\documentclass{article}

\PassOptionsToPackage{numbers}{natbib}

\usepackage[main, final]{neurips_2026}

\usepackage[utf8]{inputenc} 
\usepackage[T1]{fontenc}    
\usepackage{hyperref}       
\usepackage{url}            
\usepackage{booktabs}       
\usepackage{amsmath,amssymb,amsfonts,amsthm,bm}
\usepackage{nicefrac}       
\usepackage{microtype}      
\usepackage{xcolor}         
\usepackage{graphicx}       
\usepackage{tabularx}
\usepackage{subcaption}
\usepackage{multirow}
\usepackage{cleveref}
\usepackage{standalone}
\usepackage{tikz}
\usetikzlibrary{positioning,arrows.meta,calc}
\usepackage{makecell}
\usepackage{placeins}  

\usepackage[textwidth=1in]{todonotes}

\providecommand{\ptwo}[1]{\ifcsname ptwo@#1\endcsname\csname ptwo@#1\endcsname\else\textbf{??#1??}\fi}
\expandafter\def\csname ptwo@comma-mvr.sft-ot3.a24\endcsname{15.6}
\expandafter\def\csname ptwo@comma-mvr.sft-ot3.a25\endcsname{23.3}
\expandafter\def\csname ptwo@comma-mvr.sft-ot3.amc\endcsname{50.8}
\expandafter\def\csname ptwo@comma-mvr.sft-ot3.avg\endcsname{38.0}
\expandafter\def\csname ptwo@comma-mvr.sft-ot3.avg.sd\endcsname{1.08}
\expandafter\def\csname ptwo@comma-mvr.sft-ot3.change.a24\endcsname{\ensuremath{+15.6}}
\expandafter\def\csname ptwo@comma-mvr.sft-ot3.change.a25\endcsname{\ensuremath{+23.3}}
\expandafter\def\csname ptwo@comma-mvr.sft-ot3.change.amc\endcsname{\ensuremath{+45.0}}
\expandafter\def\csname ptwo@comma-mvr.sft-ot3.change.avg\endcsname{\ensuremath{+15.8}}
\expandafter\def\csname ptwo@comma-mvr.sft-ot3.change.gpqa\endcsname{\ensuremath{+1.9}}
\expandafter\def\csname ptwo@comma-mvr.sft-ot3.change.gsm8k\endcsname{\ensuremath{-2.0}}
\expandafter\def\csname ptwo@comma-mvr.sft-ot3.change.he\endcsname{\ensuremath{+18.9}}
\expandafter\def\csname ptwo@comma-mvr.sft-ot3.change.ife\endcsname{\ensuremath{-9.0}}
\expandafter\def\csname ptwo@comma-mvr.sft-ot3.change.jee\endcsname{\ensuremath{+17.5}}
\expandafter\def\csname ptwo@comma-mvr.sft-ot3.change.lcb\endcsname{\ensuremath{+10.2}}
\expandafter\def\csname ptwo@comma-mvr.sft-ot3.change.m500\endcsname{\ensuremath{+52.5}}
\expandafter\def\csname ptwo@comma-mvr.sft-ot3.change.mbpp\endcsname{\ensuremath{+0.1}}
\expandafter\def\csname ptwo@comma-mvr.sft-ot3.gpqa\endcsname{27.9}
\expandafter\def\csname ptwo@comma-mvr.sft-ot3.gsm8k\endcsname{49.5}
\expandafter\def\csname ptwo@comma-mvr.sft-ot3.he\endcsname{62.2}
\expandafter\def\csname ptwo@comma-mvr.sft-ot3.ife\endcsname{44.3}
\expandafter\def\csname ptwo@comma-mvr.sft-ot3.jee\endcsname{25.8}
\expandafter\def\csname ptwo@comma-mvr.sft-ot3.lcb\endcsname{13.6}
\expandafter\def\csname ptwo@comma-mvr.sft-ot3.m500\endcsname{74.7}
\expandafter\def\csname ptwo@comma-mvr.sft-ot3.mbpp\endcsname{30.1}
\expandafter\def\csname ptwo@comma-mvr.sft.a24\endcsname{0.0}
\expandafter\def\csname ptwo@comma-mvr.sft.a25\endcsname{0.0}
\expandafter\def\csname ptwo@comma-mvr.sft.amc\endcsname{5.8}
\expandafter\def\csname ptwo@comma-mvr.sft.avg\endcsname{22.2}
\expandafter\def\csname ptwo@comma-mvr.sft.avg.sd\endcsname{0.16}
\expandafter\def\csname ptwo@comma-mvr.sft.gpqa\endcsname{26.1}
\expandafter\def\csname ptwo@comma-mvr.sft.gsm8k\endcsname{51.5}
\expandafter\def\csname ptwo@comma-mvr.sft.he\endcsname{43.3}
\expandafter\def\csname ptwo@comma-mvr.sft.ife\endcsname{53.3}
\expandafter\def\csname ptwo@comma-mvr.sft.jee\endcsname{8.3}
\expandafter\def\csname ptwo@comma-mvr.sft.lcb\endcsname{3.3}
\expandafter\def\csname ptwo@comma-mvr.sft.m500\endcsname{22.2}
\expandafter\def\csname ptwo@comma-mvr.sft.mbpp\endcsname{30.1}
\expandafter\def\csname ptwo@comma.sft-ar.change.m500\endcsname{\ensuremath{+0.1}}
\expandafter\def\csname ptwo@comma.sft-ar.change.m500.hi\endcsname{\ensuremath{+1.1}}
\expandafter\def\csname ptwo@comma.sft-ar.change.m500.lo\endcsname{\ensuremath{-0.7}}
\expandafter\def\csname ptwo@comma.sft-nc.change.m500\endcsname{\ensuremath{+0.9}}
\expandafter\def\csname ptwo@comma.sft-nc.change.m500.hi\endcsname{\ensuremath{+2.0}}
\expandafter\def\csname ptwo@comma.sft-nc.change.m500.lo\endcsname{\ensuremath{-0.1}}
\expandafter\def\csname ptwo@comma.sft-ot3.a24\endcsname{0.0}
\expandafter\def\csname ptwo@comma.sft-ot3.a25\endcsname{0.0}
\expandafter\def\csname ptwo@comma.sft-ot3.amc\endcsname{0.0}
\expandafter\def\csname ptwo@comma.sft-ot3.avg\endcsname{7.5}
\expandafter\def\csname ptwo@comma.sft-ot3.avg.sd\endcsname{0.29}
\expandafter\def\csname ptwo@comma.sft-ot3.change.a24\endcsname{\ensuremath{+0.0}}
\expandafter\def\csname ptwo@comma.sft-ot3.change.a25\endcsname{\ensuremath{-1.1}}
\expandafter\def\csname ptwo@comma.sft-ot3.change.amc\endcsname{\ensuremath{-2.5}}
\expandafter\def\csname ptwo@comma.sft-ot3.change.avg\endcsname{\ensuremath{-4.0}}
\expandafter\def\csname ptwo@comma.sft-ot3.change.gpqa\endcsname{\ensuremath{+0.3}}
\expandafter\def\csname ptwo@comma.sft-ot3.change.gsm8k\endcsname{\ensuremath{+2.4}}
\expandafter\def\csname ptwo@comma.sft-ot3.change.he\endcsname{\ensuremath{-12.8}}
\expandafter\def\csname ptwo@comma.sft-ot3.change.ife\endcsname{\ensuremath{-10.1}}
\expandafter\def\csname ptwo@comma.sft-ot3.change.jee\endcsname{\ensuremath{-2.9}}
\expandafter\def\csname ptwo@comma.sft-ot3.change.lcb\endcsname{\ensuremath{-0.4}}
\expandafter\def\csname ptwo@comma.sft-ot3.change.m500\endcsname{\ensuremath{-0.3}}
\expandafter\def\csname ptwo@comma.sft-ot3.change.m500.hi\endcsname{\ensuremath{+0.5}}
\expandafter\def\csname ptwo@comma.sft-ot3.change.m500.lo\endcsname{\ensuremath{-1.2}}
\expandafter\def\csname ptwo@comma.sft-ot3.change.mbpp\endcsname{\ensuremath{-16.5}}
\expandafter\def\csname ptwo@comma.sft-ot3.gpqa\endcsname{26.8}
\expandafter\def\csname ptwo@comma.sft-ot3.gsm8k\endcsname{13.4}
\expandafter\def\csname ptwo@comma.sft-ot3.he\endcsname{1.4}
\expandafter\def\csname ptwo@comma.sft-ot3.ife\endcsname{36.8}
\expandafter\def\csname ptwo@comma.sft-ot3.jee\endcsname{2.6}
\expandafter\def\csname ptwo@comma.sft-ot3.lcb\endcsname{0.0}
\expandafter\def\csname ptwo@comma.sft-ot3.m500\endcsname{1.3}
\expandafter\def\csname ptwo@comma.sft-ot3.mbpp\endcsname{0.1}
\expandafter\def\csname ptwo@comma.sft-sr.change.m500\endcsname{\ensuremath{+0.0}}
\expandafter\def\csname ptwo@comma.sft-sr.change.m500.hi\endcsname{\ensuremath{+0.9}}
\expandafter\def\csname ptwo@comma.sft-sr.change.m500.lo\endcsname{\ensuremath{-0.9}}
\expandafter\def\csname ptwo@comma.sft.a24\endcsname{0.0}
\expandafter\def\csname ptwo@comma.sft.a25\endcsname{1.1}
\expandafter\def\csname ptwo@comma.sft.amc\endcsname{2.5}
\expandafter\def\csname ptwo@comma.sft.avg\endcsname{11.5}
\expandafter\def\csname ptwo@comma.sft.avg.sd\endcsname{0.82}
\expandafter\def\csname ptwo@comma.sft.gpqa\endcsname{26.4}
\expandafter\def\csname ptwo@comma.sft.gsm8k\endcsname{11.0}
\expandafter\def\csname ptwo@comma.sft.he\endcsname{14.2}
\expandafter\def\csname ptwo@comma.sft.ife\endcsname{46.8}
\expandafter\def\csname ptwo@comma.sft.jee\endcsname{5.5}
\expandafter\def\csname ptwo@comma.sft.lcb\endcsname{0.4}
\expandafter\def\csname ptwo@comma.sft.m500\endcsname{1.7}
\expandafter\def\csname ptwo@comma.sft.mbpp\endcsname{16.5}
\expandafter\def\csname ptwo@fineweb-mvr.sft-ot3.a24\endcsname{16.7}
\expandafter\def\csname ptwo@fineweb-mvr.sft-ot3.a25\endcsname{18.9}
\expandafter\def\csname ptwo@fineweb-mvr.sft-ot3.amc\endcsname{40.8}
\expandafter\def\csname ptwo@fineweb-mvr.sft-ot3.avg\endcsname{33.3}
\expandafter\def\csname ptwo@fineweb-mvr.sft-ot3.avg.sd\endcsname{0.95}
\expandafter\def\csname ptwo@fineweb-mvr.sft-ot3.change.a24\endcsname{\ensuremath{+15.6}}
\expandafter\def\csname ptwo@fineweb-mvr.sft-ot3.change.a25\endcsname{\ensuremath{+18.9}}
\expandafter\def\csname ptwo@fineweb-mvr.sft-ot3.change.amc\endcsname{\ensuremath{+32.5}}
\expandafter\def\csname ptwo@fineweb-mvr.sft-ot3.change.avg\endcsname{\ensuremath{+13.3}}
\expandafter\def\csname ptwo@fineweb-mvr.sft-ot3.change.gpqa\endcsname{\ensuremath{+3.7}}
\expandafter\def\csname ptwo@fineweb-mvr.sft-ot3.change.gsm8k\endcsname{\ensuremath{+0.9}}
\expandafter\def\csname ptwo@fineweb-mvr.sft-ot3.change.he\endcsname{\ensuremath{+17.7}}
\expandafter\def\csname ptwo@fineweb-mvr.sft-ot3.change.ife\endcsname{\ensuremath{-11.3}}
\expandafter\def\csname ptwo@fineweb-mvr.sft-ot3.change.jee\endcsname{\ensuremath{+12.3}}
\expandafter\def\csname ptwo@fineweb-mvr.sft-ot3.change.lcb\endcsname{\ensuremath{+8.4}}
\expandafter\def\csname ptwo@fineweb-mvr.sft-ot3.change.m500\endcsname{\ensuremath{+52.1}}
\expandafter\def\csname ptwo@fineweb-mvr.sft-ot3.change.mbpp\endcsname{\ensuremath{-4.7}}
\expandafter\def\csname ptwo@fineweb-mvr.sft-ot3.gpqa\endcsname{30.1}
\expandafter\def\csname ptwo@fineweb-mvr.sft-ot3.gsm8k\endcsname{48.0}
\expandafter\def\csname ptwo@fineweb-mvr.sft-ot3.he\endcsname{53.5}
\expandafter\def\csname ptwo@fineweb-mvr.sft-ot3.ife\endcsname{41.0}
\expandafter\def\csname ptwo@fineweb-mvr.sft-ot3.jee\endcsname{19.1}
\expandafter\def\csname ptwo@fineweb-mvr.sft-ot3.lcb\endcsname{11.3}
\expandafter\def\csname ptwo@fineweb-mvr.sft-ot3.m500\endcsname{69.4}
\expandafter\def\csname ptwo@fineweb-mvr.sft-ot3.mbpp\endcsname{17.1}
\expandafter\def\csname ptwo@fineweb-mvr.sft.a24\endcsname{1.1}
\expandafter\def\csname ptwo@fineweb-mvr.sft.a25\endcsname{0.0}
\expandafter\def\csname ptwo@fineweb-mvr.sft.amc\endcsname{8.3}
\expandafter\def\csname ptwo@fineweb-mvr.sft.avg\endcsname{20.0}
\expandafter\def\csname ptwo@fineweb-mvr.sft.avg.sd\endcsname{1.22}
\expandafter\def\csname ptwo@fineweb-mvr.sft.gpqa\endcsname{26.4}
\expandafter\def\csname ptwo@fineweb-mvr.sft.gsm8k\endcsname{47.1}
\expandafter\def\csname ptwo@fineweb-mvr.sft.he\endcsname{35.8}
\expandafter\def\csname ptwo@fineweb-mvr.sft.ife\endcsname{52.4}
\expandafter\def\csname ptwo@fineweb-mvr.sft.jee\endcsname{6.8}
\expandafter\def\csname ptwo@fineweb-mvr.sft.lcb\endcsname{2.9}
\expandafter\def\csname ptwo@fineweb-mvr.sft.m500\endcsname{17.3}
\expandafter\def\csname ptwo@fineweb-mvr.sft.mbpp\endcsname{21.8}
\expandafter\def\csname ptwo@fineweb.sft-ar.change.m500\endcsname{\ensuremath{+1.1}}
\expandafter\def\csname ptwo@fineweb.sft-ar.change.m500.hi\endcsname{\ensuremath{+1.9}}
\expandafter\def\csname ptwo@fineweb.sft-ar.change.m500.lo\endcsname{\ensuremath{+0.3}}
\expandafter\def\csname ptwo@fineweb.sft-nc.change.m500\endcsname{\ensuremath{+0.7}}
\expandafter\def\csname ptwo@fineweb.sft-nc.change.m500.hi\endcsname{\ensuremath{+1.5}}
\expandafter\def\csname ptwo@fineweb.sft-nc.change.m500.lo\endcsname{\ensuremath{+0.0}}
\expandafter\def\csname ptwo@fineweb.sft-ot3.a24\endcsname{0.0}
\expandafter\def\csname ptwo@fineweb.sft-ot3.a25\endcsname{0.0}
\expandafter\def\csname ptwo@fineweb.sft-ot3.amc\endcsname{1.7}
\expandafter\def\csname ptwo@fineweb.sft-ot3.avg\endcsname{6.2}
\expandafter\def\csname ptwo@fineweb.sft-ot3.avg.sd\endcsname{0.08}
\expandafter\def\csname ptwo@fineweb.sft-ot3.change.a24\endcsname{\ensuremath{+0.0}}
\expandafter\def\csname ptwo@fineweb.sft-ot3.change.a25\endcsname{\ensuremath{-1.1}}
\expandafter\def\csname ptwo@fineweb.sft-ot3.change.amc\endcsname{\ensuremath{+1.7}}
\expandafter\def\csname ptwo@fineweb.sft-ot3.change.avg\endcsname{\ensuremath{-1.3}}
\expandafter\def\csname ptwo@fineweb.sft-ot3.change.gpqa\endcsname{\ensuremath{-4.7}}
\expandafter\def\csname ptwo@fineweb.sft-ot3.change.gsm8k\endcsname{\ensuremath{-1.1}}
\expandafter\def\csname ptwo@fineweb.sft-ot3.change.he\endcsname{\ensuremath{-2.2}}
\expandafter\def\csname ptwo@fineweb.sft-ot3.change.ife\endcsname{\ensuremath{-4.7}}
\expandafter\def\csname ptwo@fineweb.sft-ot3.change.jee\endcsname{\ensuremath{-1.2}}
\expandafter\def\csname ptwo@fineweb.sft-ot3.change.lcb\endcsname{\ensuremath{-0.1}}
\expandafter\def\csname ptwo@fineweb.sft-ot3.change.m500\endcsname{\ensuremath{-0.2}}
\expandafter\def\csname ptwo@fineweb.sft-ot3.change.m500.hi\endcsname{\ensuremath{+0.5}}
\expandafter\def\csname ptwo@fineweb.sft-ot3.change.m500.lo\endcsname{\ensuremath{-0.8}}
\expandafter\def\csname ptwo@fineweb.sft-ot3.change.mbpp\endcsname{\ensuremath{-1.0}}
\expandafter\def\csname ptwo@fineweb.sft-ot3.gpqa\endcsname{23.9}
\expandafter\def\csname ptwo@fineweb.sft-ot3.gsm8k\endcsname{6.2}
\expandafter\def\csname ptwo@fineweb.sft-ot3.he\endcsname{0.0}
\expandafter\def\csname ptwo@fineweb.sft-ot3.ife\endcsname{33.4}
\expandafter\def\csname ptwo@fineweb.sft-ot3.jee\endcsname{1.9}
\expandafter\def\csname ptwo@fineweb.sft-ot3.lcb\endcsname{0.0}
\expandafter\def\csname ptwo@fineweb.sft-ot3.m500\endcsname{0.6}
\expandafter\def\csname ptwo@fineweb.sft-ot3.mbpp\endcsname{0.0}
\expandafter\def\csname ptwo@fineweb.sft-sr.change.m500\endcsname{\ensuremath{+1.0}}
\expandafter\def\csname ptwo@fineweb.sft-sr.change.m500.hi\endcsname{\ensuremath{+1.9}}
\expandafter\def\csname ptwo@fineweb.sft-sr.change.m500.lo\endcsname{\ensuremath{+0.1}}
\expandafter\def\csname ptwo@fineweb.sft.a24\endcsname{0.0}
\expandafter\def\csname ptwo@fineweb.sft.a25\endcsname{1.1}
\expandafter\def\csname ptwo@fineweb.sft.amc\endcsname{0.0}
\expandafter\def\csname ptwo@fineweb.sft.avg\endcsname{7.5}
\expandafter\def\csname ptwo@fineweb.sft.avg.sd\endcsname{0.37}
\expandafter\def\csname ptwo@fineweb.sft.gpqa\endcsname{28.6}
\expandafter\def\csname ptwo@fineweb.sft.gsm8k\endcsname{7.3}
\expandafter\def\csname ptwo@fineweb.sft.he\endcsname{2.2}
\expandafter\def\csname ptwo@fineweb.sft.ife\endcsname{38.1}
\expandafter\def\csname ptwo@fineweb.sft.jee\endcsname{3.1}
\expandafter\def\csname ptwo@fineweb.sft.lcb\endcsname{0.1}
\expandafter\def\csname ptwo@fineweb.sft.m500\endcsname{0.8}
\expandafter\def\csname ptwo@fineweb.sft.mbpp\endcsname{1.0}
\expandafter\def\csname ptwo@mv.ar.a24\endcsname{6.7}
\expandafter\def\csname ptwo@mv.ar.a25\endcsname{13.3}
\expandafter\def\csname ptwo@mv.ar.amc\endcsname{45.0}
\expandafter\def\csname ptwo@mv.ar.avg\endcsname{35.7}
\expandafter\def\csname ptwo@mv.ar.avg.sd\endcsname{0.72}
\expandafter\def\csname ptwo@mv.ar.change.a24\endcsname{\ensuremath{+3.3}}
\expandafter\def\csname ptwo@mv.ar.change.a25\endcsname{\ensuremath{+4.4}}
\expandafter\def\csname ptwo@mv.ar.change.amc\endcsname{\ensuremath{+19.2}}
\expandafter\def\csname ptwo@mv.ar.change.avg\endcsname{\ensuremath{+7.7}}
\expandafter\def\csname ptwo@mv.ar.change.gpqa\endcsname{\ensuremath{+2.9}}
\expandafter\def\csname ptwo@mv.ar.change.gsm8k\endcsname{\ensuremath{+4.7}}
\expandafter\def\csname ptwo@mv.ar.change.he\endcsname{\ensuremath{+14.6}}
\expandafter\def\csname ptwo@mv.ar.change.ife\endcsname{\ensuremath{-6.4}}
\expandafter\def\csname ptwo@mv.ar.change.jee\endcsname{\ensuremath{+9.9}}
\expandafter\def\csname ptwo@mv.ar.change.lcb\endcsname{\ensuremath{+4.9}}
\expandafter\def\csname ptwo@mv.ar.change.m500\endcsname{\ensuremath{+21.5}}
\expandafter\def\csname ptwo@mv.ar.change.mbpp\endcsname{\ensuremath{+6.1}}
\expandafter\def\csname ptwo@mv.ar.gpqa\endcsname{29.8}
\expandafter\def\csname ptwo@mv.ar.gsm8k\endcsname{59.7}
\expandafter\def\csname ptwo@mv.ar.he\endcsname{58.3}
\expandafter\def\csname ptwo@mv.ar.ife\endcsname{40.2}
\expandafter\def\csname ptwo@mv.ar.jee\endcsname{20.6}
\expandafter\def\csname ptwo@mv.ar.lcb\endcsname{13.8}
\expandafter\def\csname ptwo@mv.ar.m500\endcsname{68.0}
\expandafter\def\csname ptwo@mv.ar.mbpp\endcsname{37.5}
\expandafter\def\csname ptwo@mv.base.a24\endcsname{3.3}
\expandafter\def\csname ptwo@mv.base.a25\endcsname{8.9}
\expandafter\def\csname ptwo@mv.base.amc\endcsname{25.8}
\expandafter\def\csname ptwo@mv.base.avg\endcsname{28.0}
\expandafter\def\csname ptwo@mv.base.avg.sd\endcsname{2.73}
\expandafter\def\csname ptwo@mv.base.gpqa\endcsname{26.9}
\expandafter\def\csname ptwo@mv.base.gsm8k\endcsname{55.0}
\expandafter\def\csname ptwo@mv.base.he\endcsname{43.7}
\expandafter\def\csname ptwo@mv.base.ife\endcsname{46.6}
\expandafter\def\csname ptwo@mv.base.jee\endcsname{10.7}
\expandafter\def\csname ptwo@mv.base.lcb\endcsname{8.9}
\expandafter\def\csname ptwo@mv.base.m500\endcsname{46.5}
\expandafter\def\csname ptwo@mv.base.mbpp\endcsname{31.3}
\expandafter\def\csname ptwo@mv.dpo-ar.a24\endcsname{12.2}
\expandafter\def\csname ptwo@mv.dpo-ar.a25\endcsname{16.7}
\expandafter\def\csname ptwo@mv.dpo-ar.amc\endcsname{40.8}
\expandafter\def\csname ptwo@mv.dpo-ar.avg\endcsname{35.5}
\expandafter\def\csname ptwo@mv.dpo-ar.avg.sd\endcsname{0.71}
\expandafter\def\csname ptwo@mv.dpo-ar.change.a24\endcsname{\ensuremath{+11.1}}
\expandafter\def\csname ptwo@mv.dpo-ar.change.a25\endcsname{\ensuremath{+15.6}}
\expandafter\def\csname ptwo@mv.dpo-ar.change.amc\endcsname{\ensuremath{+26.7}}
\expandafter\def\csname ptwo@mv.dpo-ar.change.avg\endcsname{\ensuremath{+10.7}}
\expandafter\def\csname ptwo@mv.dpo-ar.change.gpqa\endcsname{\ensuremath{+1.7}}
\expandafter\def\csname ptwo@mv.dpo-ar.change.gsm8k\endcsname{\ensuremath{+9.9}}
\expandafter\def\csname ptwo@mv.dpo-ar.change.he\endcsname{\ensuremath{+5.7}}
\expandafter\def\csname ptwo@mv.dpo-ar.change.ife\endcsname{\ensuremath{-12.5}}
\expandafter\def\csname ptwo@mv.dpo-ar.change.jee\endcsname{\ensuremath{+12.5}}
\expandafter\def\csname ptwo@mv.dpo-ar.change.lcb\endcsname{\ensuremath{+8.1}}
\expandafter\def\csname ptwo@mv.dpo-ar.change.m500\endcsname{\ensuremath{+36.9}}
\expandafter\def\csname ptwo@mv.dpo-ar.change.mbpp\endcsname{\ensuremath{+2.1}}
\expandafter\def\csname ptwo@mv.dpo-ar.gpqa\endcsname{29.0}
\expandafter\def\csname ptwo@mv.dpo-ar.gsm8k\endcsname{57.3}
\expandafter\def\csname ptwo@mv.dpo-ar.he\endcsname{52.8}
\expandafter\def\csname ptwo@mv.dpo-ar.ife\endcsname{42.1}
\expandafter\def\csname ptwo@mv.dpo-ar.jee\endcsname{20.7}
\expandafter\def\csname ptwo@mv.dpo-ar.lcb\endcsname{14.8}
\expandafter\def\csname ptwo@mv.dpo-ar.m500\endcsname{67.1}
\expandafter\def\csname ptwo@mv.dpo-ar.mbpp\endcsname{36.7}
\expandafter\def\csname ptwo@mv.dpo-nc.a24\endcsname{7.8}
\expandafter\def\csname ptwo@mv.dpo-nc.a25\endcsname{18.9}
\expandafter\def\csname ptwo@mv.dpo-nc.amc\endcsname{43.3}
\expandafter\def\csname ptwo@mv.dpo-nc.avg\endcsname{37.3}
\expandafter\def\csname ptwo@mv.dpo-nc.avg.sd\endcsname{1.03}
\expandafter\def\csname ptwo@mv.dpo-nc.change.a24\endcsname{\ensuremath{+6.7}}
\expandafter\def\csname ptwo@mv.dpo-nc.change.a25\endcsname{\ensuremath{+17.8}}
\expandafter\def\csname ptwo@mv.dpo-nc.change.amc\endcsname{\ensuremath{+29.2}}
\expandafter\def\csname ptwo@mv.dpo-nc.change.avg\endcsname{\ensuremath{+12.5}}
\expandafter\def\csname ptwo@mv.dpo-nc.change.gpqa\endcsname{\ensuremath{+1.3}}
\expandafter\def\csname ptwo@mv.dpo-nc.change.gsm8k\endcsname{\ensuremath{+24.4}}
\expandafter\def\csname ptwo@mv.dpo-nc.change.he\endcsname{\ensuremath{+5.7}}
\expandafter\def\csname ptwo@mv.dpo-nc.change.ife\endcsname{\ensuremath{-10.7}}
\expandafter\def\csname ptwo@mv.dpo-nc.change.jee\endcsname{\ensuremath{+14.1}}
\expandafter\def\csname ptwo@mv.dpo-nc.change.lcb\endcsname{\ensuremath{+7.7}}
\expandafter\def\csname ptwo@mv.dpo-nc.change.m500\endcsname{\ensuremath{+38.5}}
\expandafter\def\csname ptwo@mv.dpo-nc.change.mbpp\endcsname{\ensuremath{+3.1}}
\expandafter\def\csname ptwo@mv.dpo-nc.gpqa\endcsname{28.6}
\expandafter\def\csname ptwo@mv.dpo-nc.gsm8k\endcsname{71.8}
\expandafter\def\csname ptwo@mv.dpo-nc.he\endcsname{52.8}
\expandafter\def\csname ptwo@mv.dpo-nc.ife\endcsname{43.9}
\expandafter\def\csname ptwo@mv.dpo-nc.jee\endcsname{22.2}
\expandafter\def\csname ptwo@mv.dpo-nc.lcb\endcsname{14.4}
\expandafter\def\csname ptwo@mv.dpo-nc.m500\endcsname{68.7}
\expandafter\def\csname ptwo@mv.dpo-nc.mbpp\endcsname{37.7}
\expandafter\def\csname ptwo@mv.dpo-ot3.a24\endcsname{0.0}
\expandafter\def\csname ptwo@mv.dpo-ot3.a25\endcsname{4.4}
\expandafter\def\csname ptwo@mv.dpo-ot3.amc\endcsname{17.5}
\expandafter\def\csname ptwo@mv.dpo-ot3.avg\endcsname{25.3}
\expandafter\def\csname ptwo@mv.dpo-ot3.avg.sd\endcsname{0.80}
\expandafter\def\csname ptwo@mv.dpo-ot3.change.a24\endcsname{\ensuremath{-1.1}}
\expandafter\def\csname ptwo@mv.dpo-ot3.change.a25\endcsname{\ensuremath{+3.3}}
\expandafter\def\csname ptwo@mv.dpo-ot3.change.amc\endcsname{\ensuremath{+3.3}}
\expandafter\def\csname ptwo@mv.dpo-ot3.change.avg\endcsname{\ensuremath{+0.5}}
\expandafter\def\csname ptwo@mv.dpo-ot3.change.gpqa\endcsname{\ensuremath{-0.2}}
\expandafter\def\csname ptwo@mv.dpo-ot3.change.gsm8k\endcsname{\ensuremath{-3.0}}
\expandafter\def\csname ptwo@mv.dpo-ot3.change.he\endcsname{\ensuremath{-1.0}}
\expandafter\def\csname ptwo@mv.dpo-ot3.change.ife\endcsname{\ensuremath{-5.3}}
\expandafter\def\csname ptwo@mv.dpo-ot3.change.jee\endcsname{\ensuremath{+3.3}}
\expandafter\def\csname ptwo@mv.dpo-ot3.change.lcb\endcsname{\ensuremath{+1.9}}
\expandafter\def\csname ptwo@mv.dpo-ot3.change.m500\endcsname{\ensuremath{+4.3}}
\expandafter\def\csname ptwo@mv.dpo-ot3.change.mbpp\endcsname{\ensuremath{-0.1}}
\expandafter\def\csname ptwo@mv.dpo-ot3.gpqa\endcsname{27.1}
\expandafter\def\csname ptwo@mv.dpo-ot3.gsm8k\endcsname{44.4}
\expandafter\def\csname ptwo@mv.dpo-ot3.he\endcsname{46.1}
\expandafter\def\csname ptwo@mv.dpo-ot3.ife\endcsname{49.2}
\expandafter\def\csname ptwo@mv.dpo-ot3.jee\endcsname{11.5}
\expandafter\def\csname ptwo@mv.dpo-ot3.lcb\endcsname{8.6}
\expandafter\def\csname ptwo@mv.dpo-ot3.m500\endcsname{34.4}
\expandafter\def\csname ptwo@mv.dpo-ot3.mbpp\endcsname{34.5}
\expandafter\def\csname ptwo@mv.dpo-sr.a24\endcsname{6.7}
\expandafter\def\csname ptwo@mv.dpo-sr.a25\endcsname{6.7}
\expandafter\def\csname ptwo@mv.dpo-sr.amc\endcsname{29.2}
\expandafter\def\csname ptwo@mv.dpo-sr.avg\endcsname{26.2}
\expandafter\def\csname ptwo@mv.dpo-sr.avg.sd\endcsname{1.18}
\expandafter\def\csname ptwo@mv.dpo-sr.change.a24\endcsname{\ensuremath{+5.6}}
\expandafter\def\csname ptwo@mv.dpo-sr.change.a25\endcsname{\ensuremath{+5.6}}
\expandafter\def\csname ptwo@mv.dpo-sr.change.amc\endcsname{\ensuremath{+15.0}}
\expandafter\def\csname ptwo@mv.dpo-sr.change.avg\endcsname{\ensuremath{+1.4}}
\expandafter\def\csname ptwo@mv.dpo-sr.change.gpqa\endcsname{\ensuremath{-2.7}}
\expandafter\def\csname ptwo@mv.dpo-sr.change.gsm8k\endcsname{\ensuremath{+10.2}}
\expandafter\def\csname ptwo@mv.dpo-sr.change.he\endcsname{\ensuremath{-17.5}}
\expandafter\def\csname ptwo@mv.dpo-sr.change.ife\endcsname{\ensuremath{-13.4}}
\expandafter\def\csname ptwo@mv.dpo-sr.change.jee\endcsname{\ensuremath{+1.9}}
\expandafter\def\csname ptwo@mv.dpo-sr.change.lcb\endcsname{\ensuremath{-0.5}}
\expandafter\def\csname ptwo@mv.dpo-sr.change.m500\endcsname{\ensuremath{+23.4}}
\expandafter\def\csname ptwo@mv.dpo-sr.change.mbpp\endcsname{\ensuremath{-11.7}}
\expandafter\def\csname ptwo@mv.dpo-sr.gpqa\endcsname{24.6}
\expandafter\def\csname ptwo@mv.dpo-sr.gsm8k\endcsname{57.6}
\expandafter\def\csname ptwo@mv.dpo-sr.he\endcsname{29.7}
\expandafter\def\csname ptwo@mv.dpo-sr.ife\endcsname{41.2}
\expandafter\def\csname ptwo@mv.dpo-sr.jee\endcsname{10.1}
\expandafter\def\csname ptwo@mv.dpo-sr.lcb\endcsname{6.2}
\expandafter\def\csname ptwo@mv.dpo-sr.m500\endcsname{53.5}
\expandafter\def\csname ptwo@mv.dpo-sr.mbpp\endcsname{22.9}
\expandafter\def\csname ptwo@mv.dpo.a24\endcsname{1.1}
\expandafter\def\csname ptwo@mv.dpo.a25\endcsname{1.1}
\expandafter\def\csname ptwo@mv.dpo.amc\endcsname{14.2}
\expandafter\def\csname ptwo@mv.dpo.avg\endcsname{24.8}
\expandafter\def\csname ptwo@mv.dpo.avg.sd\endcsname{1.13}
\expandafter\def\csname ptwo@mv.dpo.change.a24\endcsname{\ensuremath{+0.0}}
\expandafter\def\csname ptwo@mv.dpo.change.a25\endcsname{\ensuremath{+1.1}}
\expandafter\def\csname ptwo@mv.dpo.change.amc\endcsname{\ensuremath{+5.8}}
\expandafter\def\csname ptwo@mv.dpo.change.avg\endcsname{\ensuremath{+1.3}}
\expandafter\def\csname ptwo@mv.dpo.change.gpqa\endcsname{\ensuremath{-0.2}}
\expandafter\def\csname ptwo@mv.dpo.change.gsm8k\endcsname{\ensuremath{+1.1}}
\expandafter\def\csname ptwo@mv.dpo.change.he\endcsname{\ensuremath{+2.2}}
\expandafter\def\csname ptwo@mv.dpo.change.ife\endcsname{\ensuremath{+0.6}}
\expandafter\def\csname ptwo@mv.dpo.change.jee\endcsname{\ensuremath{+0.4}}
\expandafter\def\csname ptwo@mv.dpo.change.lcb\endcsname{\ensuremath{-0.3}}
\expandafter\def\csname ptwo@mv.dpo.change.m500\endcsname{\ensuremath{+0.9}}
\expandafter\def\csname ptwo@mv.dpo.change.mbpp\endcsname{\ensuremath{+2.7}}
\expandafter\def\csname ptwo@mv.dpo.gpqa\endcsname{27.3}
\expandafter\def\csname ptwo@mv.dpo.gsm8k\endcsname{47.4}
\expandafter\def\csname ptwo@mv.dpo.he\endcsname{47.2}
\expandafter\def\csname ptwo@mv.dpo.ife\endcsname{54.6}
\expandafter\def\csname ptwo@mv.dpo.jee\endcsname{8.2}
\expandafter\def\csname ptwo@mv.dpo.lcb\endcsname{6.7}
\expandafter\def\csname ptwo@mv.dpo.m500\endcsname{30.1}
\expandafter\def\csname ptwo@mv.dpo.mbpp\endcsname{34.6}
\expandafter\def\csname ptwo@mv.nc.a24\endcsname{11.1}
\expandafter\def\csname ptwo@mv.nc.a25\endcsname{14.4}
\expandafter\def\csname ptwo@mv.nc.amc\endcsname{44.2}
\expandafter\def\csname ptwo@mv.nc.avg\endcsname{35.8}
\expandafter\def\csname ptwo@mv.nc.avg.sd\endcsname{0.68}
\expandafter\def\csname ptwo@mv.nc.change.a24\endcsname{\ensuremath{+7.8}}
\expandafter\def\csname ptwo@mv.nc.change.a25\endcsname{\ensuremath{+5.6}}
\expandafter\def\csname ptwo@mv.nc.change.amc\endcsname{\ensuremath{+18.3}}
\expandafter\def\csname ptwo@mv.nc.change.avg\endcsname{\ensuremath{+7.8}}
\expandafter\def\csname ptwo@mv.nc.change.gpqa\endcsname{\ensuremath{+1.7}}
\expandafter\def\csname ptwo@mv.nc.change.gsm8k\endcsname{\ensuremath{+4.8}}
\expandafter\def\csname ptwo@mv.nc.change.he\endcsname{\ensuremath{+11.0}}
\expandafter\def\csname ptwo@mv.nc.change.ife\endcsname{\ensuremath{-3.5}}
\expandafter\def\csname ptwo@mv.nc.change.jee\endcsname{\ensuremath{+9.9}}
\expandafter\def\csname ptwo@mv.nc.change.lcb\endcsname{\ensuremath{+3.7}}
\expandafter\def\csname ptwo@mv.nc.change.m500\endcsname{\ensuremath{+20.5}}
\expandafter\def\csname ptwo@mv.nc.change.mbpp\endcsname{\ensuremath{+6.3}}
\expandafter\def\csname ptwo@mv.nc.gpqa\endcsname{28.6}
\expandafter\def\csname ptwo@mv.nc.gsm8k\endcsname{59.9}
\expandafter\def\csname ptwo@mv.nc.he\endcsname{54.7}
\expandafter\def\csname ptwo@mv.nc.ife\endcsname{43.1}
\expandafter\def\csname ptwo@mv.nc.jee\endcsname{20.6}
\expandafter\def\csname ptwo@mv.nc.lcb\endcsname{12.6}
\expandafter\def\csname ptwo@mv.nc.m500\endcsname{67.0}
\expandafter\def\csname ptwo@mv.nc.mbpp\endcsname{37.7}
\expandafter\def\csname ptwo@mv.ot3.a24\endcsname{8.9}
\expandafter\def\csname ptwo@mv.ot3.a25\endcsname{25.6}
\expandafter\def\csname ptwo@mv.ot3.amc\endcsname{42.5}
\expandafter\def\csname ptwo@mv.ot3.avg\endcsname{35.6}
\expandafter\def\csname ptwo@mv.ot3.avg.sd\endcsname{1.15}
\expandafter\def\csname ptwo@mv.ot3.change.a24\endcsname{\ensuremath{+5.6}}
\expandafter\def\csname ptwo@mv.ot3.change.a25\endcsname{\ensuremath{+16.7}}
\expandafter\def\csname ptwo@mv.ot3.change.amc\endcsname{\ensuremath{+16.7}}
\expandafter\def\csname ptwo@mv.ot3.change.avg\endcsname{\ensuremath{+7.6}}
\expandafter\def\csname ptwo@mv.ot3.change.gpqa\endcsname{\ensuremath{+3.2}}
\expandafter\def\csname ptwo@mv.ot3.change.gsm8k\endcsname{\ensuremath{+3.7}}
\expandafter\def\csname ptwo@mv.ot3.change.he\endcsname{\ensuremath{+11.0}}
\expandafter\def\csname ptwo@mv.ot3.change.ife\endcsname{\ensuremath{-5.7}}
\expandafter\def\csname ptwo@mv.ot3.change.jee\endcsname{\ensuremath{+7.7}}
\expandafter\def\csname ptwo@mv.ot3.change.lcb\endcsname{\ensuremath{+4.4}}
\expandafter\def\csname ptwo@mv.ot3.change.m500\endcsname{\ensuremath{+23.3}}
\expandafter\def\csname ptwo@mv.ot3.change.mbpp\endcsname{\ensuremath{-2.5}}
\expandafter\def\csname ptwo@mv.ot3.gpqa\endcsname{30.1}
\expandafter\def\csname ptwo@mv.ot3.gsm8k\endcsname{58.8}
\expandafter\def\csname ptwo@mv.ot3.he\endcsname{54.7}
\expandafter\def\csname ptwo@mv.ot3.ife\endcsname{40.9}
\expandafter\def\csname ptwo@mv.ot3.jee\endcsname{18.4}
\expandafter\def\csname ptwo@mv.ot3.lcb\endcsname{13.4}
\expandafter\def\csname ptwo@mv.ot3.m500\endcsname{69.8}
\expandafter\def\csname ptwo@mv.ot3.mbpp\endcsname{28.8}
\expandafter\def\csname ptwo@mv.sft-ar.a24\endcsname{10.0}
\expandafter\def\csname ptwo@mv.sft-ar.a25\endcsname{15.6}
\expandafter\def\csname ptwo@mv.sft-ar.amc\endcsname{45.0}
\expandafter\def\csname ptwo@mv.sft-ar.avg\endcsname{35.3}
\expandafter\def\csname ptwo@mv.sft-ar.avg.sd\endcsname{0.47}
\expandafter\def\csname ptwo@mv.sft-ar.change.a24\endcsname{\ensuremath{+8.9}}
\expandafter\def\csname ptwo@mv.sft-ar.change.a25\endcsname{\ensuremath{+15.6}}
\expandafter\def\csname ptwo@mv.sft-ar.change.amc\endcsname{\ensuremath{+36.7}}
\expandafter\def\csname ptwo@mv.sft-ar.change.avg\endcsname{\ensuremath{+11.9}}
\expandafter\def\csname ptwo@mv.sft-ar.change.gpqa\endcsname{\ensuremath{-1.3}}
\expandafter\def\csname ptwo@mv.sft-ar.change.gsm8k\endcsname{\ensuremath{+10.9}}
\expandafter\def\csname ptwo@mv.sft-ar.change.he\endcsname{\ensuremath{+9.8}}
\expandafter\def\csname ptwo@mv.sft-ar.change.ife\endcsname{\ensuremath{-12.4}}
\expandafter\def\csname ptwo@mv.sft-ar.change.jee\endcsname{\ensuremath{+13.2}}
\expandafter\def\csname ptwo@mv.sft-ar.change.lcb\endcsname{\ensuremath{+7.2}}
\expandafter\def\csname ptwo@mv.sft-ar.change.m500\endcsname{\ensuremath{+38.0}}
\expandafter\def\csname ptwo@mv.sft-ar.change.m500.hi\endcsname{\ensuremath{+41.4}}
\expandafter\def\csname ptwo@mv.sft-ar.change.m500.lo\endcsname{\ensuremath{+34.5}}
\expandafter\def\csname ptwo@mv.sft-ar.change.mbpp\endcsname{\ensuremath{+4.3}}
\expandafter\def\csname ptwo@mv.sft-ar.gpqa\endcsname{26.1}
\expandafter\def\csname ptwo@mv.sft-ar.gsm8k\endcsname{57.2}
\expandafter\def\csname ptwo@mv.sft-ar.he\endcsname{54.7}
\expandafter\def\csname ptwo@mv.sft-ar.ife\endcsname{41.6}
\expandafter\def\csname ptwo@mv.sft-ar.jee\endcsname{20.9}
\expandafter\def\csname ptwo@mv.sft-ar.lcb\endcsname{14.2}
\expandafter\def\csname ptwo@mv.sft-ar.m500\endcsname{67.2}
\expandafter\def\csname ptwo@mv.sft-ar.mbpp\endcsname{36.1}
\expandafter\def\csname ptwo@mv.sft-nc.a24\endcsname{11.1}
\expandafter\def\csname ptwo@mv.sft-nc.a25\endcsname{16.7}
\expandafter\def\csname ptwo@mv.sft-nc.amc\endcsname{44.2}
\expandafter\def\csname ptwo@mv.sft-nc.avg\endcsname{37.4}
\expandafter\def\csname ptwo@mv.sft-nc.avg.sd\endcsname{0.34}
\expandafter\def\csname ptwo@mv.sft-nc.change.a24\endcsname{\ensuremath{+10.0}}
\expandafter\def\csname ptwo@mv.sft-nc.change.a25\endcsname{\ensuremath{+16.7}}
\expandafter\def\csname ptwo@mv.sft-nc.change.amc\endcsname{\ensuremath{+35.8}}
\expandafter\def\csname ptwo@mv.sft-nc.change.avg\endcsname{\ensuremath{+13.9}}
\expandafter\def\csname ptwo@mv.sft-nc.change.gpqa\endcsname{\ensuremath{+0.7}}
\expandafter\def\csname ptwo@mv.sft-nc.change.gsm8k\endcsname{\ensuremath{+25.8}}
\expandafter\def\csname ptwo@mv.sft-nc.change.he\endcsname{\ensuremath{+10.2}}
\expandafter\def\csname ptwo@mv.sft-nc.change.ife\endcsname{\ensuremath{-9.9}}
\expandafter\def\csname ptwo@mv.sft-nc.change.jee\endcsname{\ensuremath{+13.1}}
\expandafter\def\csname ptwo@mv.sft-nc.change.lcb\endcsname{\ensuremath{+6.7}}
\expandafter\def\csname ptwo@mv.sft-nc.change.m500\endcsname{\ensuremath{+38.9}}
\expandafter\def\csname ptwo@mv.sft-nc.change.m500.hi\endcsname{\ensuremath{+42.1}}
\expandafter\def\csname ptwo@mv.sft-nc.change.m500.lo\endcsname{\ensuremath{+35.6}}
\expandafter\def\csname ptwo@mv.sft-nc.change.mbpp\endcsname{\ensuremath{+5.3}}
\expandafter\def\csname ptwo@mv.sft-nc.gpqa\endcsname{28.1}
\expandafter\def\csname ptwo@mv.sft-nc.gsm8k\endcsname{72.0}
\expandafter\def\csname ptwo@mv.sft-nc.he\endcsname{55.1}
\expandafter\def\csname ptwo@mv.sft-nc.ife\endcsname{44.1}
\expandafter\def\csname ptwo@mv.sft-nc.jee\endcsname{20.9}
\expandafter\def\csname ptwo@mv.sft-nc.lcb\endcsname{13.6}
\expandafter\def\csname ptwo@mv.sft-nc.m500\endcsname{68.1}
\expandafter\def\csname ptwo@mv.sft-nc.mbpp\endcsname{37.2}
\expandafter\def\csname ptwo@mv.sft-ot3.a24\endcsname{11.1}
\expandafter\def\csname ptwo@mv.sft-ot3.a25\endcsname{16.7}
\expandafter\def\csname ptwo@mv.sft-ot3.amc\endcsname{46.7}
\expandafter\def\csname ptwo@mv.sft-ot3.avg\endcsname{34.1}
\expandafter\def\csname ptwo@mv.sft-ot3.avg.sd\endcsname{0.93}
\expandafter\def\csname ptwo@mv.sft-ot3.change.a24\endcsname{\ensuremath{+10.0}}
\expandafter\def\csname ptwo@mv.sft-ot3.change.a25\endcsname{\ensuremath{+16.7}}
\expandafter\def\csname ptwo@mv.sft-ot3.change.amc\endcsname{\ensuremath{+38.3}}
\expandafter\def\csname ptwo@mv.sft-ot3.change.avg\endcsname{\ensuremath{+10.7}}
\expandafter\def\csname ptwo@mv.sft-ot3.change.gpqa\endcsname{\ensuremath{+1.3}}
\expandafter\def\csname ptwo@mv.sft-ot3.change.gsm8k\endcsname{\ensuremath{+2.7}}
\expandafter\def\csname ptwo@mv.sft-ot3.change.he\endcsname{\ensuremath{+6.1}}
\expandafter\def\csname ptwo@mv.sft-ot3.change.ife\endcsname{\ensuremath{-11.9}}
\expandafter\def\csname ptwo@mv.sft-ot3.change.jee\endcsname{\ensuremath{+11.0}}
\expandafter\def\csname ptwo@mv.sft-ot3.change.lcb\endcsname{\ensuremath{+4.5}}
\expandafter\def\csname ptwo@mv.sft-ot3.change.m500\endcsname{\ensuremath{+41.8}}
\expandafter\def\csname ptwo@mv.sft-ot3.change.m500.hi\endcsname{\ensuremath{+45.1}}
\expandafter\def\csname ptwo@mv.sft-ot3.change.m500.lo\endcsname{\ensuremath{+38.5}}
\expandafter\def\csname ptwo@mv.sft-ot3.change.mbpp\endcsname{\ensuremath{-3.4}}
\expandafter\def\csname ptwo@mv.sft-ot3.gpqa\endcsname{28.8}
\expandafter\def\csname ptwo@mv.sft-ot3.gsm8k\endcsname{49.0}
\expandafter\def\csname ptwo@mv.sft-ot3.he\endcsname{51.0}
\expandafter\def\csname ptwo@mv.sft-ot3.ife\endcsname{42.1}
\expandafter\def\csname ptwo@mv.sft-ot3.jee\endcsname{18.8}
\expandafter\def\csname ptwo@mv.sft-ot3.lcb\endcsname{11.5}
\expandafter\def\csname ptwo@mv.sft-ot3.m500\endcsname{71.0}
\expandafter\def\csname ptwo@mv.sft-ot3.mbpp\endcsname{28.5}
\expandafter\def\csname ptwo@mv.sft-sr.a24\endcsname{4.4}
\expandafter\def\csname ptwo@mv.sft-sr.a25\endcsname{7.8}
\expandafter\def\csname ptwo@mv.sft-sr.amc\endcsname{28.3}
\expandafter\def\csname ptwo@mv.sft-sr.avg\endcsname{26.2}
\expandafter\def\csname ptwo@mv.sft-sr.avg.sd\endcsname{0.48}
\expandafter\def\csname ptwo@mv.sft-sr.change.a24\endcsname{\ensuremath{+3.3}}
\expandafter\def\csname ptwo@mv.sft-sr.change.a25\endcsname{\ensuremath{+7.8}}
\expandafter\def\csname ptwo@mv.sft-sr.change.amc\endcsname{\ensuremath{+20.0}}
\expandafter\def\csname ptwo@mv.sft-sr.change.avg\endcsname{\ensuremath{+2.7}}
\expandafter\def\csname ptwo@mv.sft-sr.change.gpqa\endcsname{\ensuremath{-2.2}}
\expandafter\def\csname ptwo@mv.sft-sr.change.gsm8k\endcsname{\ensuremath{+11.5}}
\expandafter\def\csname ptwo@mv.sft-sr.change.he\endcsname{\ensuremath{-15.4}}
\expandafter\def\csname ptwo@mv.sft-sr.change.ife\endcsname{\ensuremath{-12.8}}
\expandafter\def\csname ptwo@mv.sft-sr.change.jee\endcsname{\ensuremath{+2.4}}
\expandafter\def\csname ptwo@mv.sft-sr.change.lcb\endcsname{\ensuremath{+0.8}}
\expandafter\def\csname ptwo@mv.sft-sr.change.m500\endcsname{\ensuremath{+24.9}}
\expandafter\def\csname ptwo@mv.sft-sr.change.m500.hi\endcsname{\ensuremath{+28.2}}
\expandafter\def\csname ptwo@mv.sft-sr.change.m500.lo\endcsname{\ensuremath{+21.7}}
\expandafter\def\csname ptwo@mv.sft-sr.change.mbpp\endcsname{\ensuremath{-10.1}}
\expandafter\def\csname ptwo@mv.sft-sr.gpqa\endcsname{25.3}
\expandafter\def\csname ptwo@mv.sft-sr.gsm8k\endcsname{57.8}
\expandafter\def\csname ptwo@mv.sft-sr.he\endcsname{29.5}
\expandafter\def\csname ptwo@mv.sft-sr.ife\endcsname{41.2}
\expandafter\def\csname ptwo@mv.sft-sr.jee\endcsname{10.2}
\expandafter\def\csname ptwo@mv.sft-sr.lcb\endcsname{7.8}
\expandafter\def\csname ptwo@mv.sft-sr.m500\endcsname{54.1}
\expandafter\def\csname ptwo@mv.sft-sr.mbpp\endcsname{21.8}
\expandafter\def\csname ptwo@mv.sft.a24\endcsname{1.1}
\expandafter\def\csname ptwo@mv.sft.a25\endcsname{0.0}
\expandafter\def\csname ptwo@mv.sft.amc\endcsname{8.3}
\expandafter\def\csname ptwo@mv.sft.avg\endcsname{23.4}
\expandafter\def\csname ptwo@mv.sft.avg.sd\endcsname{0.31}
\expandafter\def\csname ptwo@mv.sft.change.a24\endcsname{\ensuremath{-2.2}}
\expandafter\def\csname ptwo@mv.sft.change.a25\endcsname{\ensuremath{-8.9}}
\expandafter\def\csname ptwo@mv.sft.change.amc\endcsname{\ensuremath{-17.5}}
\expandafter\def\csname ptwo@mv.sft.change.avg\endcsname{\ensuremath{-4.5}}
\expandafter\def\csname ptwo@mv.sft.change.gpqa\endcsname{\ensuremath{+0.5}}
\expandafter\def\csname ptwo@mv.sft.change.gsm8k\endcsname{\ensuremath{-8.7}}
\expandafter\def\csname ptwo@mv.sft.change.he\endcsname{\ensuremath{+1.2}}
\expandafter\def\csname ptwo@mv.sft.change.ife\endcsname{\ensuremath{+7.4}}
\expandafter\def\csname ptwo@mv.sft.change.jee\endcsname{\ensuremath{-2.9}}
\expandafter\def\csname ptwo@mv.sft.change.lcb\endcsname{\ensuremath{-2.0}}
\expandafter\def\csname ptwo@mv.sft.change.m500\endcsname{\ensuremath{-17.3}}
\expandafter\def\csname ptwo@mv.sft.change.mbpp\endcsname{\ensuremath{+0.5}}
\expandafter\def\csname ptwo@mv.sft.gpqa\endcsname{27.4}
\expandafter\def\csname ptwo@mv.sft.gsm8k\endcsname{46.3}
\expandafter\def\csname ptwo@mv.sft.he\endcsname{44.9}
\expandafter\def\csname ptwo@mv.sft.ife\endcsname{54.0}
\expandafter\def\csname ptwo@mv.sft.jee\endcsname{7.8}
\expandafter\def\csname ptwo@mv.sft.lcb\endcsname{7.0}
\expandafter\def\csname ptwo@mv.sft.m500\endcsname{29.2}
\expandafter\def\csname ptwo@mv.sft.mbpp\endcsname{31.9}
\expandafter\def\csname ptwo@mv.sr.a24\endcsname{4.4}
\expandafter\def\csname ptwo@mv.sr.a25\endcsname{6.7}
\expandafter\def\csname ptwo@mv.sr.amc\endcsname{32.5}
\expandafter\def\csname ptwo@mv.sr.avg\endcsname{27.0}
\expandafter\def\csname ptwo@mv.sr.avg.sd\endcsname{0.34}
\expandafter\def\csname ptwo@mv.sr.change.a24\endcsname{\ensuremath{+1.1}}
\expandafter\def\csname ptwo@mv.sr.change.a25\endcsname{\ensuremath{-2.2}}
\expandafter\def\csname ptwo@mv.sr.change.amc\endcsname{\ensuremath{+6.7}}
\expandafter\def\csname ptwo@mv.sr.change.avg\endcsname{\ensuremath{-1.0}}
\expandafter\def\csname ptwo@mv.sr.change.gpqa\endcsname{\ensuremath{-1.0}}
\expandafter\def\csname ptwo@mv.sr.change.gsm8k\endcsname{\ensuremath{+7.9}}
\expandafter\def\csname ptwo@mv.sr.change.he\endcsname{\ensuremath{-12.2}}
\expandafter\def\csname ptwo@mv.sr.change.ife\endcsname{\ensuremath{-5.0}}
\expandafter\def\csname ptwo@mv.sr.change.jee\endcsname{\ensuremath{-0.3}}
\expandafter\def\csname ptwo@mv.sr.change.lcb\endcsname{\ensuremath{-0.4}}
\expandafter\def\csname ptwo@mv.sr.change.m500\endcsname{\ensuremath{+4.9}}
\expandafter\def\csname ptwo@mv.sr.change.mbpp\endcsname{\ensuremath{-10.7}}
\expandafter\def\csname ptwo@mv.sr.gpqa\endcsname{25.9}
\expandafter\def\csname ptwo@mv.sr.gsm8k\endcsname{63.0}
\expandafter\def\csname ptwo@mv.sr.he\endcsname{31.5}
\expandafter\def\csname ptwo@mv.sr.ife\endcsname{41.6}
\expandafter\def\csname ptwo@mv.sr.jee\endcsname{10.4}
\expandafter\def\csname ptwo@mv.sr.lcb\endcsname{8.6}
\expandafter\def\csname ptwo@mv.sr.m500\endcsname{51.4}
\expandafter\def\csname ptwo@mv.sr.mbpp\endcsname{20.6}
\expandafter\def\csname ptwo@mvnoot3.base.a24\endcsname{1.1}
\expandafter\def\csname ptwo@mvnoot3.base.a25\endcsname{0.0}
\expandafter\def\csname ptwo@mvnoot3.base.amc\endcsname{12.5}
\expandafter\def\csname ptwo@mvnoot3.base.avg\endcsname{23.7}
\expandafter\def\csname ptwo@mvnoot3.base.avg.sd\endcsname{0.91}
\expandafter\def\csname ptwo@mvnoot3.base.gpqa\endcsname{26.1}
\expandafter\def\csname ptwo@mvnoot3.base.gsm8k\endcsname{55.7}
\expandafter\def\csname ptwo@mvnoot3.base.he\endcsname{36.4}
\expandafter\def\csname ptwo@mvnoot3.base.ife\endcsname{49.4}
\expandafter\def\csname ptwo@mvnoot3.base.jee\endcsname{11.0}
\expandafter\def\csname ptwo@mvnoot3.base.lcb\endcsname{6.6}
\expandafter\def\csname ptwo@mvnoot3.base.m500\endcsname{29.8}
\expandafter\def\csname ptwo@mvnoot3.base.mbpp\endcsname{32.3}
\expandafter\def\csname ptwo@mvnoot3.ot3.a24\endcsname{2.2}
\expandafter\def\csname ptwo@mvnoot3.ot3.a25\endcsname{3.3}
\expandafter\def\csname ptwo@mvnoot3.ot3.amc\endcsname{14.2}
\expandafter\def\csname ptwo@mvnoot3.ot3.avg\endcsname{25.4}
\expandafter\def\csname ptwo@mvnoot3.ot3.avg.sd\endcsname{0.50}
\expandafter\def\csname ptwo@mvnoot3.ot3.change.a24\endcsname{\ensuremath{+1.1}}
\expandafter\def\csname ptwo@mvnoot3.ot3.change.a25\endcsname{\ensuremath{+3.3}}
\expandafter\def\csname ptwo@mvnoot3.ot3.change.amc\endcsname{\ensuremath{+1.7}}
\expandafter\def\csname ptwo@mvnoot3.ot3.change.avg\endcsname{\ensuremath{+1.7}}
\expandafter\def\csname ptwo@mvnoot3.ot3.change.gpqa\endcsname{\ensuremath{+1.9}}
\expandafter\def\csname ptwo@mvnoot3.ot3.change.gsm8k\endcsname{\ensuremath{+2.8}}
\expandafter\def\csname ptwo@mvnoot3.ot3.change.he\endcsname{\ensuremath{+3.5}}
\expandafter\def\csname ptwo@mvnoot3.ot3.change.ife\endcsname{\ensuremath{-3.3}}
\expandafter\def\csname ptwo@mvnoot3.ot3.change.jee\endcsname{\ensuremath{-0.6}}
\expandafter\def\csname ptwo@mvnoot3.ot3.change.lcb\endcsname{\ensuremath{-1.6}}
\expandafter\def\csname ptwo@mvnoot3.ot3.change.m500\endcsname{\ensuremath{+8.7}}
\expandafter\def\csname ptwo@mvnoot3.ot3.change.mbpp\endcsname{\ensuremath{+1.3}}
\expandafter\def\csname ptwo@mvnoot3.ot3.gpqa\endcsname{27.9}
\expandafter\def\csname ptwo@mvnoot3.ot3.gsm8k\endcsname{58.5}
\expandafter\def\csname ptwo@mvnoot3.ot3.he\endcsname{39.8}
\expandafter\def\csname ptwo@mvnoot3.ot3.ife\endcsname{46.1}
\expandafter\def\csname ptwo@mvnoot3.ot3.jee\endcsname{10.4}
\expandafter\def\csname ptwo@mvnoot3.ot3.lcb\endcsname{5.0}
\expandafter\def\csname ptwo@mvnoot3.ot3.m500\endcsname{38.5}
\expandafter\def\csname ptwo@mvnoot3.ot3.mbpp\endcsname{33.5}
\expandafter\def\csname ptwo@nemotron-mvr.sft-ot3.a24\endcsname{16.7}
\expandafter\def\csname ptwo@nemotron-mvr.sft-ot3.a25\endcsname{12.2}
\expandafter\def\csname ptwo@nemotron-mvr.sft-ot3.amc\endcsname{46.7}
\expandafter\def\csname ptwo@nemotron-mvr.sft-ot3.avg\endcsname{35.3}
\expandafter\def\csname ptwo@nemotron-mvr.sft-ot3.avg.sd\endcsname{0.26}
\expandafter\def\csname ptwo@nemotron-mvr.sft-ot3.change.a24\endcsname{\ensuremath{+16.7}}
\expandafter\def\csname ptwo@nemotron-mvr.sft-ot3.change.a25\endcsname{\ensuremath{+12.2}}
\expandafter\def\csname ptwo@nemotron-mvr.sft-ot3.change.amc\endcsname{\ensuremath{+31.7}}
\expandafter\def\csname ptwo@nemotron-mvr.sft-ot3.change.avg\endcsname{\ensuremath{+14.2}}
\expandafter\def\csname ptwo@nemotron-mvr.sft-ot3.change.gpqa\endcsname{\ensuremath{+4.5}}
\expandafter\def\csname ptwo@nemotron-mvr.sft-ot3.change.gsm8k\endcsname{\ensuremath{+2.0}}
\expandafter\def\csname ptwo@nemotron-mvr.sft-ot3.change.he\endcsname{\ensuremath{+18.7}}
\expandafter\def\csname ptwo@nemotron-mvr.sft-ot3.change.ife\endcsname{\ensuremath{-11.0}}
\expandafter\def\csname ptwo@nemotron-mvr.sft-ot3.change.jee\endcsname{\ensuremath{+13.6}}
\expandafter\def\csname ptwo@nemotron-mvr.sft-ot3.change.lcb\endcsname{\ensuremath{+11.4}}
\expandafter\def\csname ptwo@nemotron-mvr.sft-ot3.change.m500\endcsname{\ensuremath{+52.9}}
\expandafter\def\csname ptwo@nemotron-mvr.sft-ot3.change.mbpp\endcsname{\ensuremath{+3.0}}
\expandafter\def\csname ptwo@nemotron-mvr.sft-ot3.gpqa\endcsname{31.3}
\expandafter\def\csname ptwo@nemotron-mvr.sft-ot3.gsm8k\endcsname{48.2}
\expandafter\def\csname ptwo@nemotron-mvr.sft-ot3.he\endcsname{57.7}
\expandafter\def\csname ptwo@nemotron-mvr.sft-ot3.ife\endcsname{39.4}
\expandafter\def\csname ptwo@nemotron-mvr.sft-ot3.jee\endcsname{23.0}
\expandafter\def\csname ptwo@nemotron-mvr.sft-ot3.lcb\endcsname{12.7}
\expandafter\def\csname ptwo@nemotron-mvr.sft-ot3.m500\endcsname{72.1}
\expandafter\def\csname ptwo@nemotron-mvr.sft-ot3.mbpp\endcsname{28.6}
\expandafter\def\csname ptwo@nemotron-mvr.sft.a24\endcsname{0.0}
\expandafter\def\csname ptwo@nemotron-mvr.sft.a25\endcsname{0.0}
\expandafter\def\csname ptwo@nemotron-mvr.sft.amc\endcsname{15.0}
\expandafter\def\csname ptwo@nemotron-mvr.sft.avg\endcsname{21.2}
\expandafter\def\csname ptwo@nemotron-mvr.sft.avg.sd\endcsname{0.37}
\expandafter\def\csname ptwo@nemotron-mvr.sft.gpqa\endcsname{26.8}
\expandafter\def\csname ptwo@nemotron-mvr.sft.gsm8k\endcsname{46.3}
\expandafter\def\csname ptwo@nemotron-mvr.sft.he\endcsname{39.0}
\expandafter\def\csname ptwo@nemotron-mvr.sft.ife\endcsname{50.5}
\expandafter\def\csname ptwo@nemotron-mvr.sft.jee\endcsname{9.4}
\expandafter\def\csname ptwo@nemotron-mvr.sft.lcb\endcsname{1.4}
\expandafter\def\csname ptwo@nemotron-mvr.sft.m500\endcsname{19.1}
\expandafter\def\csname ptwo@nemotron-mvr.sft.mbpp\endcsname{25.6}
\expandafter\def\csname ptwo@nemotron.sft-ar.change.m500\endcsname{\ensuremath{+1.3}}
\expandafter\def\csname ptwo@nemotron.sft-ar.change.m500.hi\endcsname{\ensuremath{+2.4}}
\expandafter\def\csname ptwo@nemotron.sft-ar.change.m500.lo\endcsname{\ensuremath{+0.1}}
\expandafter\def\csname ptwo@nemotron.sft-nc.change.m500\endcsname{\ensuremath{+1.0}}
\expandafter\def\csname ptwo@nemotron.sft-nc.change.m500.hi\endcsname{\ensuremath{+2.1}}
\expandafter\def\csname ptwo@nemotron.sft-nc.change.m500.lo\endcsname{\ensuremath{-0.1}}
\expandafter\def\csname ptwo@nemotron.sft-ot3.a24\endcsname{0.0}
\expandafter\def\csname ptwo@nemotron.sft-ot3.a25\endcsname{0.0}
\expandafter\def\csname ptwo@nemotron.sft-ot3.amc\endcsname{1.7}
\expandafter\def\csname ptwo@nemotron.sft-ot3.avg\endcsname{6.6}
\expandafter\def\csname ptwo@nemotron.sft-ot3.avg.sd\endcsname{0.59}
\expandafter\def\csname ptwo@nemotron.sft-ot3.change.a24\endcsname{\ensuremath{+0.0}}
\expandafter\def\csname ptwo@nemotron.sft-ot3.change.a25\endcsname{\ensuremath{+0.0}}
\expandafter\def\csname ptwo@nemotron.sft-ot3.change.amc\endcsname{\ensuremath{-0.8}}
\expandafter\def\csname ptwo@nemotron.sft-ot3.change.avg\endcsname{\ensuremath{-1.3}}
\expandafter\def\csname ptwo@nemotron.sft-ot3.change.gpqa\endcsname{\ensuremath{-1.0}}
\expandafter\def\csname ptwo@nemotron.sft-ot3.change.gsm8k\endcsname{\ensuremath{-0.3}}
\expandafter\def\csname ptwo@nemotron.sft-ot3.change.he\endcsname{\ensuremath{-2.0}}
\expandafter\def\csname ptwo@nemotron.sft-ot3.change.ife\endcsname{\ensuremath{-10.0}}
\expandafter\def\csname ptwo@nemotron.sft-ot3.change.jee\endcsname{\ensuremath{+1.4}}
\expandafter\def\csname ptwo@nemotron.sft-ot3.change.lcb\endcsname{\ensuremath{+0.0}}
\expandafter\def\csname ptwo@nemotron.sft-ot3.change.m500\endcsname{\ensuremath{+0.0}}
\expandafter\def\csname ptwo@nemotron.sft-ot3.change.m500.hi\endcsname{\ensuremath{+0.9}}
\expandafter\def\csname ptwo@nemotron.sft-ot3.change.m500.lo\endcsname{\ensuremath{-0.9}}
\expandafter\def\csname ptwo@nemotron.sft-ot3.change.mbpp\endcsname{\ensuremath{-1.6}}
\expandafter\def\csname ptwo@nemotron.sft-ot3.gpqa\endcsname{24.2}
\expandafter\def\csname ptwo@nemotron.sft-ot3.gsm8k\endcsname{6.3}
\expandafter\def\csname ptwo@nemotron.sft-ot3.he\endcsname{0.2}
\expandafter\def\csname ptwo@nemotron.sft-ot3.ife\endcsname{34.7}
\expandafter\def\csname ptwo@nemotron.sft-ot3.jee\endcsname{3.7}
\expandafter\def\csname ptwo@nemotron.sft-ot3.lcb\endcsname{0.0}
\expandafter\def\csname ptwo@nemotron.sft-ot3.m500\endcsname{1.5}
\expandafter\def\csname ptwo@nemotron.sft-ot3.mbpp\endcsname{0.0}
\expandafter\def\csname ptwo@nemotron.sft-sr.change.m500\endcsname{\ensuremath{+0.0}}
\expandafter\def\csname ptwo@nemotron.sft-sr.change.m500.hi\endcsname{\ensuremath{+0.9}}
\expandafter\def\csname ptwo@nemotron.sft-sr.change.m500.lo\endcsname{\ensuremath{-0.9}}
\expandafter\def\csname ptwo@nemotron.sft.a24\endcsname{0.0}
\expandafter\def\csname ptwo@nemotron.sft.a25\endcsname{0.0}
\expandafter\def\csname ptwo@nemotron.sft.amc\endcsname{2.5}
\expandafter\def\csname ptwo@nemotron.sft.avg\endcsname{7.9}
\expandafter\def\csname ptwo@nemotron.sft.avg.sd\endcsname{0.08}
\expandafter\def\csname ptwo@nemotron.sft.gpqa\endcsname{25.3}
\expandafter\def\csname ptwo@nemotron.sft.gsm8k\endcsname{6.6}
\expandafter\def\csname ptwo@nemotron.sft.he\endcsname{2.2}
\expandafter\def\csname ptwo@nemotron.sft.ife\endcsname{44.7}
\expandafter\def\csname ptwo@nemotron.sft.jee\endcsname{2.3}
\expandafter\def\csname ptwo@nemotron.sft.lcb\endcsname{0.0}
\expandafter\def\csname ptwo@nemotron.sft.m500\endcsname{1.5}
\expandafter\def\csname ptwo@nemotron.sft.mbpp\endcsname{1.6}
\expandafter\def\csname ptwo@noot3-gap.base.a24\endcsname{2.2}
\expandafter\def\csname ptwo@noot3-gap.base.a25\endcsname{8.9}
\expandafter\def\csname ptwo@noot3-gap.base.amc\endcsname{13.3}
\expandafter\def\csname ptwo@noot3-gap.base.avg\endcsname{4.3}
\expandafter\def\csname ptwo@noot3-gap.base.gpqa\endcsname{0.8}
\expandafter\def\csname ptwo@noot3-gap.base.gsm8k\endcsname{\ensuremath{-0.7}}
\expandafter\def\csname ptwo@noot3-gap.base.he\endcsname{7.3}
\expandafter\def\csname ptwo@noot3-gap.base.ife\endcsname{\ensuremath{-2.8}}
\expandafter\def\csname ptwo@noot3-gap.base.jee\endcsname{\ensuremath{-0.3}}
\expandafter\def\csname ptwo@noot3-gap.base.lcb\endcsname{2.3}
\expandafter\def\csname ptwo@noot3-gap.base.m500\endcsname{16.7}
\expandafter\def\csname ptwo@noot3-gap.base.mbpp\endcsname{\ensuremath{-0.9}}
\expandafter\def\csname ptwo@noot3-gap.ot3.a24\endcsname{6.7}
\expandafter\def\csname ptwo@noot3-gap.ot3.a25\endcsname{22.2}
\expandafter\def\csname ptwo@noot3-gap.ot3.amc\endcsname{28.3}
\expandafter\def\csname ptwo@noot3-gap.ot3.avg\endcsname{10.2}
\expandafter\def\csname ptwo@noot3-gap.ot3.gpqa\endcsname{2.2}
\expandafter\def\csname ptwo@noot3-gap.ot3.gsm8k\endcsname{0.3}
\expandafter\def\csname ptwo@noot3-gap.ot3.he\endcsname{14.8}
\expandafter\def\csname ptwo@noot3-gap.ot3.ife\endcsname{\ensuremath{-5.2}}
\expandafter\def\csname ptwo@noot3-gap.ot3.jee\endcsname{8.0}
\expandafter\def\csname ptwo@noot3-gap.ot3.lcb\endcsname{8.4}
\expandafter\def\csname ptwo@noot3-gap.ot3.m500\endcsname{31.3}
\expandafter\def\csname ptwo@noot3-gap.ot3.mbpp\endcsname{\ensuremath{-4.7}}
\expandafter\def\csname ptwo@qwen25.sft-ot3.a24\endcsname{4.4}
\expandafter\def\csname ptwo@qwen25.sft-ot3.a25\endcsname{1.1}
\expandafter\def\csname ptwo@qwen25.sft-ot3.amc\endcsname{26.7}
\expandafter\def\csname ptwo@qwen25.sft-ot3.avg\endcsname{22.9}
\expandafter\def\csname ptwo@qwen25.sft-ot3.avg.sd\endcsname{0.70}
\expandafter\def\csname ptwo@qwen25.sft-ot3.change.a24\endcsname{\ensuremath{+4.4}}
\expandafter\def\csname ptwo@qwen25.sft-ot3.change.a25\endcsname{\ensuremath{+1.1}}
\expandafter\def\csname ptwo@qwen25.sft-ot3.change.amc\endcsname{\ensuremath{+20.0}}
\expandafter\def\csname ptwo@qwen25.sft-ot3.change.avg\endcsname{\ensuremath{-0.7}}
\expandafter\def\csname ptwo@qwen25.sft-ot3.change.gpqa\endcsname{\ensuremath{+0.0}}
\expandafter\def\csname ptwo@qwen25.sft-ot3.change.gsm8k\endcsname{\ensuremath{+2.5}}
\expandafter\def\csname ptwo@qwen25.sft-ot3.change.he\endcsname{\ensuremath{-24.8}}
\expandafter\def\csname ptwo@qwen25.sft-ot3.change.ife\endcsname{\ensuremath{-14.3}}
\expandafter\def\csname ptwo@qwen25.sft-ot3.change.jee\endcsname{\ensuremath{+7.2}}
\expandafter\def\csname ptwo@qwen25.sft-ot3.change.lcb\endcsname{\ensuremath{-0.3}}
\expandafter\def\csname ptwo@qwen25.sft-ot3.change.m500\endcsname{\ensuremath{+23.9}}
\expandafter\def\csname ptwo@qwen25.sft-ot3.change.mbpp\endcsname{\ensuremath{-27.6}}
\expandafter\def\csname ptwo@qwen25.sft-ot3.gpqa\endcsname{25.9}
\expandafter\def\csname ptwo@qwen25.sft-ot3.gsm8k\endcsname{57.6}
\expandafter\def\csname ptwo@qwen25.sft-ot3.he\endcsname{21.7}
\expandafter\def\csname ptwo@qwen25.sft-ot3.ife\endcsname{40.6}
\expandafter\def\csname ptwo@qwen25.sft-ot3.jee\endcsname{14.1}
\expandafter\def\csname ptwo@qwen25.sft-ot3.lcb\endcsname{2.8}
\expandafter\def\csname ptwo@qwen25.sft-ot3.m500\endcsname{44.9}
\expandafter\def\csname ptwo@qwen25.sft-ot3.mbpp\endcsname{12.3}
\expandafter\def\csname ptwo@qwen25.sft.a24\endcsname{0.0}
\expandafter\def\csname ptwo@qwen25.sft.a25\endcsname{0.0}
\expandafter\def\csname ptwo@qwen25.sft.amc\endcsname{6.7}
\expandafter\def\csname ptwo@qwen25.sft.avg\endcsname{23.6}
\expandafter\def\csname ptwo@qwen25.sft.avg.sd\endcsname{0.32}
\expandafter\def\csname ptwo@qwen25.sft.gpqa\endcsname{25.9}
\expandafter\def\csname ptwo@qwen25.sft.gsm8k\endcsname{55.1}
\expandafter\def\csname ptwo@qwen25.sft.he\endcsname{46.5}
\expandafter\def\csname ptwo@qwen25.sft.ife\endcsname{54.9}
\expandafter\def\csname ptwo@qwen25.sft.jee\endcsname{6.9}
\expandafter\def\csname ptwo@qwen25.sft.lcb\endcsname{3.1}
\expandafter\def\csname ptwo@qwen25.sft.m500\endcsname{21.0}
\expandafter\def\csname ptwo@qwen25.sft.mbpp\endcsname{39.9}
\expandafter\def\csname ptwo@qwen3.sft-ot3.a24\endcsname{0.0}
\expandafter\def\csname ptwo@qwen3.sft-ot3.a25\endcsname{0.0}
\expandafter\def\csname ptwo@qwen3.sft-ot3.amc\endcsname{1.7}
\expandafter\def\csname ptwo@qwen3.sft-ot3.avg\endcsname{11.3}
\expandafter\def\csname ptwo@qwen3.sft-ot3.avg.sd\endcsname{0.31}
\expandafter\def\csname ptwo@qwen3.sft-ot3.change.a24\endcsname{\ensuremath{-1.1}}
\expandafter\def\csname ptwo@qwen3.sft-ot3.change.a25\endcsname{\ensuremath{+0.0}}
\expandafter\def\csname ptwo@qwen3.sft-ot3.change.amc\endcsname{\ensuremath{-10.8}}
\expandafter\def\csname ptwo@qwen3.sft-ot3.change.avg\endcsname{\ensuremath{-17.2}}
\expandafter\def\csname ptwo@qwen3.sft-ot3.change.gpqa\endcsname{\ensuremath{+0.5}}
\expandafter\def\csname ptwo@qwen3.sft-ot3.change.gsm8k\endcsname{\ensuremath{-39.0}}
\expandafter\def\csname ptwo@qwen3.sft-ot3.change.he\endcsname{\ensuremath{-51.2}}
\expandafter\def\csname ptwo@qwen3.sft-ot3.change.ife\endcsname{\ensuremath{-20.3}}
\expandafter\def\csname ptwo@qwen3.sft-ot3.change.jee\endcsname{\ensuremath{-10.7}}
\expandafter\def\csname ptwo@qwen3.sft-ot3.change.lcb\endcsname{\ensuremath{-2.9}}
\expandafter\def\csname ptwo@qwen3.sft-ot3.change.m500\endcsname{\ensuremath{-13.8}}
\expandafter\def\csname ptwo@qwen3.sft-ot3.change.mbpp\endcsname{\ensuremath{-39.8}}
\expandafter\def\csname ptwo@qwen3.sft-ot3.gpqa\endcsname{29.0}
\expandafter\def\csname ptwo@qwen3.sft-ot3.gsm8k\endcsname{25.7}
\expandafter\def\csname ptwo@qwen3.sft-ot3.he\endcsname{8.5}
\expandafter\def\csname ptwo@qwen3.sft-ot3.ife\endcsname{38.8}
\expandafter\def\csname ptwo@qwen3.sft-ot3.jee\endcsname{2.0}
\expandafter\def\csname ptwo@qwen3.sft-ot3.lcb\endcsname{0.5}
\expandafter\def\csname ptwo@qwen3.sft-ot3.m500\endcsname{10.9}
\expandafter\def\csname ptwo@qwen3.sft-ot3.mbpp\endcsname{6.7}
\expandafter\def\csname ptwo@qwen3.sft.a24\endcsname{1.1}
\expandafter\def\csname ptwo@qwen3.sft.a25\endcsname{0.0}
\expandafter\def\csname ptwo@qwen3.sft.amc\endcsname{12.5}
\expandafter\def\csname ptwo@qwen3.sft.avg\endcsname{28.5}
\expandafter\def\csname ptwo@qwen3.sft.avg.sd\endcsname{0.95}
\expandafter\def\csname ptwo@qwen3.sft.gpqa\endcsname{28.5}
\expandafter\def\csname ptwo@qwen3.sft.gsm8k\endcsname{64.7}
\expandafter\def\csname ptwo@qwen3.sft.he\endcsname{59.8}
\expandafter\def\csname ptwo@qwen3.sft.ife\endcsname{59.1}
\expandafter\def\csname ptwo@qwen3.sft.jee\endcsname{12.7}
\expandafter\def\csname ptwo@qwen3.sft.lcb\endcsname{3.4}
\expandafter\def\csname ptwo@qwen3.sft.m500\endcsname{24.7}
\expandafter\def\csname ptwo@qwen3.sft.mbpp\endcsname{46.5}
\expandafter\def\csname ptwo@smollm.sft-ar.change.m500\endcsname{\ensuremath{+5.9}}
\expandafter\def\csname ptwo@smollm.sft-ar.change.m500.hi\endcsname{\ensuremath{+8.1}}
\expandafter\def\csname ptwo@smollm.sft-ar.change.m500.lo\endcsname{\ensuremath{+3.9}}
\expandafter\def\csname ptwo@smollm.sft-nc.change.m500\endcsname{\ensuremath{+5.3}}
\expandafter\def\csname ptwo@smollm.sft-nc.change.m500.hi\endcsname{\ensuremath{+7.3}}
\expandafter\def\csname ptwo@smollm.sft-nc.change.m500.lo\endcsname{\ensuremath{+3.3}}
\expandafter\def\csname ptwo@smollm.sft-ot3.a24\endcsname{0.0}
\expandafter\def\csname ptwo@smollm.sft-ot3.a25\endcsname{0.0}
\expandafter\def\csname ptwo@smollm.sft-ot3.amc\endcsname{1.7}
\expandafter\def\csname ptwo@smollm.sft-ot3.avg\endcsname{11.6}
\expandafter\def\csname ptwo@smollm.sft-ot3.avg.sd\endcsname{0.16}
\expandafter\def\csname ptwo@smollm.sft-ot3.change.a24\endcsname{\ensuremath{+0.0}}
\expandafter\def\csname ptwo@smollm.sft-ot3.change.a25\endcsname{\ensuremath{+0.0}}
\expandafter\def\csname ptwo@smollm.sft-ot3.change.amc\endcsname{\ensuremath{+0.0}}
\expandafter\def\csname ptwo@smollm.sft-ot3.change.avg\endcsname{\ensuremath{-3.8}}
\expandafter\def\csname ptwo@smollm.sft-ot3.change.gpqa\endcsname{\ensuremath{+1.2}}
\expandafter\def\csname ptwo@smollm.sft-ot3.change.gsm8k\endcsname{\ensuremath{-2.8}}
\expandafter\def\csname ptwo@smollm.sft-ot3.change.he\endcsname{\ensuremath{-9.3}}
\expandafter\def\csname ptwo@smollm.sft-ot3.change.ife\endcsname{\ensuremath{-12.2}}
\expandafter\def\csname ptwo@smollm.sft-ot3.change.jee\endcsname{\ensuremath{-4.5}}
\expandafter\def\csname ptwo@smollm.sft-ot3.change.lcb\endcsname{\ensuremath{-0.7}}
\expandafter\def\csname ptwo@smollm.sft-ot3.change.m500\endcsname{\ensuremath{-0.1}}
\expandafter\def\csname ptwo@smollm.sft-ot3.change.m500.hi\endcsname{\ensuremath{+1.6}}
\expandafter\def\csname ptwo@smollm.sft-ot3.change.m500.lo\endcsname{\ensuremath{-1.9}}
\expandafter\def\csname ptwo@smollm.sft-ot3.change.mbpp\endcsname{\ensuremath{-12.8}}
\expandafter\def\csname ptwo@smollm.sft-ot3.gpqa\endcsname{26.3}
\expandafter\def\csname ptwo@smollm.sft-ot3.gsm8k\endcsname{23.1}
\expandafter\def\csname ptwo@smollm.sft-ot3.he\endcsname{14.2}
\expandafter\def\csname ptwo@smollm.sft-ot3.ife\endcsname{41.7}
\expandafter\def\csname ptwo@smollm.sft-ot3.jee\endcsname{3.6}
\expandafter\def\csname ptwo@smollm.sft-ot3.lcb\endcsname{0.2}
\expandafter\def\csname ptwo@smollm.sft-ot3.m500\endcsname{6.6}
\expandafter\def\csname ptwo@smollm.sft-ot3.mbpp\endcsname{10.5}
\expandafter\def\csname ptwo@smollm.sft-sr.change.m500\endcsname{\ensuremath{+6.3}}
\expandafter\def\csname ptwo@smollm.sft-sr.change.m500.hi\endcsname{\ensuremath{+8.3}}
\expandafter\def\csname ptwo@smollm.sft-sr.change.m500.lo\endcsname{\ensuremath{+4.3}}
\expandafter\def\csname ptwo@smollm.sft.a24\endcsname{0.0}
\expandafter\def\csname ptwo@smollm.sft.a25\endcsname{0.0}
\expandafter\def\csname ptwo@smollm.sft.amc\endcsname{1.7}
\expandafter\def\csname ptwo@smollm.sft.avg\endcsname{15.4}
\expandafter\def\csname ptwo@smollm.sft.avg.sd\endcsname{0.53}
\expandafter\def\csname ptwo@smollm.sft.gpqa\endcsname{25.1}
\expandafter\def\csname ptwo@smollm.sft.gsm8k\endcsname{25.9}
\expandafter\def\csname ptwo@smollm.sft.he\endcsname{23.6}
\expandafter\def\csname ptwo@smollm.sft.ife\endcsname{53.8}
\expandafter\def\csname ptwo@smollm.sft.jee\endcsname{8.1}
\expandafter\def\csname ptwo@smollm.sft.lcb\endcsname{0.9}
\expandafter\def\csname ptwo@smollm.sft.m500\endcsname{6.7}
\expandafter\def\csname ptwo@smollm.sft.mbpp\endcsname{23.3}

\providecommand{\pstat}[1]{\ifcsname pstat@#1\endcsname\csname pstat@#1\endcsname\else\textbf{??#1??}\fi}
\expandafter\def\csname pstat@abl.noinst.a24\endcsname{\ensuremath{+0.0}}
\expandafter\def\csname pstat@abl.noinst.a24.hi\endcsname{\ensuremath{+0.0}}
\expandafter\def\csname pstat@abl.noinst.a24.lo\endcsname{\ensuremath{+0.0}}
\expandafter\def\csname pstat@abl.noinst.a24.q\endcsname{--}
\expandafter\def\csname pstat@abl.noinst.a25\endcsname{\ensuremath{+0.0}}
\expandafter\def\csname pstat@abl.noinst.a25.hi\endcsname{\ensuremath{+0.0}}
\expandafter\def\csname pstat@abl.noinst.a25.lo\endcsname{\ensuremath{+0.0}}
\expandafter\def\csname pstat@abl.noinst.a25.q\endcsname{--}
\expandafter\def\csname pstat@abl.noinst.amc\endcsname{\ensuremath{+0.0}}
\expandafter\def\csname pstat@abl.noinst.amc.hi\endcsname{\ensuremath{+0.0}}
\expandafter\def\csname pstat@abl.noinst.amc.lo\endcsname{\ensuremath{+0.0}}
\expandafter\def\csname pstat@abl.noinst.amc.q\endcsname{--}
\expandafter\def\csname pstat@abl.noinst.base16k.suite\endcsname{\ensuremath{-12.9}}
\expandafter\def\csname pstat@abl.noinst.base16k.suite.hi\endcsname{\ensuremath{-11.5}}
\expandafter\def\csname pstat@abl.noinst.base16k.suite.lo\endcsname{\ensuremath{-14.3}}
\expandafter\def\csname pstat@abl.noinst.base16k.suite.q\endcsname{$<0.001$}
\expandafter\def\csname pstat@abl.noinst.base4k.suite\endcsname{\ensuremath{-3.7}}
\expandafter\def\csname pstat@abl.noinst.base4k.suite.hi\endcsname{\ensuremath{-2.7}}
\expandafter\def\csname pstat@abl.noinst.base4k.suite.lo\endcsname{\ensuremath{-4.7}}
\expandafter\def\csname pstat@abl.noinst.base4k.suite.q\endcsname{$<0.001$}
\expandafter\def\csname pstat@abl.noinst.dpo16k.suite\endcsname{\ensuremath{-7.7}}
\expandafter\def\csname pstat@abl.noinst.dpo16k.suite.hi\endcsname{\ensuremath{-6.5}}
\expandafter\def\csname pstat@abl.noinst.dpo16k.suite.lo\endcsname{\ensuremath{-8.8}}
\expandafter\def\csname pstat@abl.noinst.dpo16k.suite.q\endcsname{$<0.001$}
\expandafter\def\csname pstat@abl.noinst.dpo4k.suite\endcsname{\ensuremath{-9.1}}
\expandafter\def\csname pstat@abl.noinst.dpo4k.suite.hi\endcsname{\ensuremath{-7.7}}
\expandafter\def\csname pstat@abl.noinst.dpo4k.suite.lo\endcsname{\ensuremath{-10.5}}
\expandafter\def\csname pstat@abl.noinst.dpo4k.suite.q\endcsname{$<0.001$}
\expandafter\def\csname pstat@abl.noinst.gpqa\endcsname{\ensuremath{+1.7}}
\expandafter\def\csname pstat@abl.noinst.gpqa.hi\endcsname{\ensuremath{+9.9}}
\expandafter\def\csname pstat@abl.noinst.gpqa.lo\endcsname{\ensuremath{-6.7}}
\expandafter\def\csname pstat@abl.noinst.gpqa.q\endcsname{$0.713$}
\expandafter\def\csname pstat@abl.noinst.gsm8k\endcsname{\ensuremath{-32.1}}
\expandafter\def\csname pstat@abl.noinst.gsm8k.hi\endcsname{\ensuremath{-29.4}}
\expandafter\def\csname pstat@abl.noinst.gsm8k.lo\endcsname{\ensuremath{-34.7}}
\expandafter\def\csname pstat@abl.noinst.gsm8k.q\endcsname{$<0.001$}
\expandafter\def\csname pstat@abl.noinst.he\endcsname{\ensuremath{-23.4}}
\expandafter\def\csname pstat@abl.noinst.he.hi\endcsname{\ensuremath{-16.5}}
\expandafter\def\csname pstat@abl.noinst.he.lo\endcsname{\ensuremath{-30.5}}
\expandafter\def\csname pstat@abl.noinst.he.q\endcsname{$<0.001$}
\expandafter\def\csname pstat@abl.noinst.ife\endcsname{\ensuremath{-3.4}}
\expandafter\def\csname pstat@abl.noinst.ife.hi\endcsname{\ensuremath{+0.1}}
\expandafter\def\csname pstat@abl.noinst.ife.lo\endcsname{\ensuremath{-6.9}}
\expandafter\def\csname pstat@abl.noinst.ife.q\endcsname{$0.079$}
\expandafter\def\csname pstat@abl.noinst.jee\endcsname{\ensuremath{-2.1}}
\expandafter\def\csname pstat@abl.noinst.jee.hi\endcsname{\ensuremath{-0.3}}
\expandafter\def\csname pstat@abl.noinst.jee.lo\endcsname{\ensuremath{-3.9}}
\expandafter\def\csname pstat@abl.noinst.jee.q\endcsname{$0.036$}
\expandafter\def\csname pstat@abl.noinst.lcb\endcsname{\ensuremath{-0.3}}
\expandafter\def\csname pstat@abl.noinst.lcb.hi\endcsname{\ensuremath{+0.4}}
\expandafter\def\csname pstat@abl.noinst.lcb.lo\endcsname{\ensuremath{-1.1}}
\expandafter\def\csname pstat@abl.noinst.lcb.q\endcsname{$0.677$}
\expandafter\def\csname pstat@abl.noinst.m500\endcsname{\ensuremath{-3.5}}
\expandafter\def\csname pstat@abl.noinst.m500.hi\endcsname{\ensuremath{-1.5}}
\expandafter\def\csname pstat@abl.noinst.m500.lo\endcsname{\ensuremath{-5.5}}
\expandafter\def\csname pstat@abl.noinst.m500.q\endcsname{$<0.001$}
\expandafter\def\csname pstat@abl.noinst.mbpp\endcsname{\ensuremath{-18.9}}
\expandafter\def\csname pstat@abl.noinst.mbpp.hi\endcsname{\ensuremath{-14.9}}
\expandafter\def\csname pstat@abl.noinst.mbpp.lo\endcsname{\ensuremath{-23.1}}
\expandafter\def\csname pstat@abl.noinst.mbpp.q\endcsname{$<0.001$}
\expandafter\def\csname pstat@abl.noinst.sft16k.suite\endcsname{\ensuremath{-7.4}}
\expandafter\def\csname pstat@abl.noinst.sft16k.suite.hi\endcsname{\ensuremath{-6.3}}
\expandafter\def\csname pstat@abl.noinst.sft16k.suite.lo\endcsname{\ensuremath{-8.6}}
\expandafter\def\csname pstat@abl.noinst.sft16k.suite.q\endcsname{$<0.001$}
\expandafter\def\csname pstat@abl.noinst.sft4k.suite\endcsname{\ensuremath{-9.0}}
\expandafter\def\csname pstat@abl.noinst.sft4k.suite.hi\endcsname{\ensuremath{-7.8}}
\expandafter\def\csname pstat@abl.noinst.sft4k.suite.lo\endcsname{\ensuremath{-10.3}}
\expandafter\def\csname pstat@abl.noinst.sft4k.suite.q\endcsname{$<0.001$}
\expandafter\def\csname pstat@abl.noinst.suite.max\endcsname{\ensuremath{-3.7}}
\expandafter\def\csname pstat@abl.noinst.suite.min\endcsname{\ensuremath{-12.9}}
\expandafter\def\csname pstat@abl.noweb.a24\endcsname{\ensuremath{+3.3}}
\expandafter\def\csname pstat@abl.noweb.a24.hi\endcsname{\ensuremath{+10.0}}
\expandafter\def\csname pstat@abl.noweb.a24.lo\endcsname{\ensuremath{+0.0}}
\expandafter\def\csname pstat@abl.noweb.a24.q\endcsname{$0.916$}
\expandafter\def\csname pstat@abl.noweb.a25\endcsname{\ensuremath{+0.0}}
\expandafter\def\csname pstat@abl.noweb.a25.hi\endcsname{\ensuremath{+0.0}}
\expandafter\def\csname pstat@abl.noweb.a25.lo\endcsname{\ensuremath{+0.0}}
\expandafter\def\csname pstat@abl.noweb.a25.q\endcsname{--}
\expandafter\def\csname pstat@abl.noweb.amc\endcsname{\ensuremath{+7.5}}
\expandafter\def\csname pstat@abl.noweb.amc.hi\endcsname{\ensuremath{+17.5}}
\expandafter\def\csname pstat@abl.noweb.amc.lo\endcsname{\ensuremath{+0.0}}
\expandafter\def\csname pstat@abl.noweb.amc.q\endcsname{$0.210$}
\expandafter\def\csname pstat@abl.noweb.base16k.suite\endcsname{\ensuremath{+0.1}}
\expandafter\def\csname pstat@abl.noweb.base16k.suite.hi\endcsname{\ensuremath{+1.6}}
\expandafter\def\csname pstat@abl.noweb.base16k.suite.lo\endcsname{\ensuremath{-1.4}}
\expandafter\def\csname pstat@abl.noweb.base16k.suite.q\endcsname{$0.932$}
\expandafter\def\csname pstat@abl.noweb.base4k.suite\endcsname{\ensuremath{+10.0}}
\expandafter\def\csname pstat@abl.noweb.base4k.suite.hi\endcsname{\ensuremath{+11.4}}
\expandafter\def\csname pstat@abl.noweb.base4k.suite.lo\endcsname{\ensuremath{+8.6}}
\expandafter\def\csname pstat@abl.noweb.base4k.suite.q\endcsname{$<0.001$}
\expandafter\def\csname pstat@abl.noweb.dpo16k.suite\endcsname{\ensuremath{+2.7}}
\expandafter\def\csname pstat@abl.noweb.dpo16k.suite.hi\endcsname{\ensuremath{+4.2}}
\expandafter\def\csname pstat@abl.noweb.dpo16k.suite.lo\endcsname{\ensuremath{+1.2}}
\expandafter\def\csname pstat@abl.noweb.dpo16k.suite.q\endcsname{$<0.001$}
\expandafter\def\csname pstat@abl.noweb.dpo4k.suite\endcsname{\ensuremath{+1.5}}
\expandafter\def\csname pstat@abl.noweb.dpo4k.suite.hi\endcsname{\ensuremath{+3.0}}
\expandafter\def\csname pstat@abl.noweb.dpo4k.suite.lo\endcsname{\ensuremath{+0.1}}
\expandafter\def\csname pstat@abl.noweb.dpo4k.suite.q\endcsname{$0.047$}
\expandafter\def\csname pstat@abl.noweb.gpqa\endcsname{\ensuremath{-1.2}}
\expandafter\def\csname pstat@abl.noweb.gpqa.hi\endcsname{\ensuremath{+4.7}}
\expandafter\def\csname pstat@abl.noweb.gpqa.lo\endcsname{\ensuremath{-7.1}}
\expandafter\def\csname pstat@abl.noweb.gpqa.q\endcsname{$0.916$}
\expandafter\def\csname pstat@abl.noweb.gsm8k\endcsname{\ensuremath{-3.2}}
\expandafter\def\csname pstat@abl.noweb.gsm8k.hi\endcsname{\ensuremath{-0.3}}
\expandafter\def\csname pstat@abl.noweb.gsm8k.lo\endcsname{\ensuremath{-6.0}}
\expandafter\def\csname pstat@abl.noweb.gsm8k.q\endcsname{$0.155$}
\expandafter\def\csname pstat@abl.noweb.he\endcsname{\ensuremath{+2.8}}
\expandafter\def\csname pstat@abl.noweb.he.hi\endcsname{\ensuremath{+9.6}}
\expandafter\def\csname pstat@abl.noweb.he.lo\endcsname{\ensuremath{-3.9}}
\expandafter\def\csname pstat@abl.noweb.he.q\endcsname{$0.838$}
\expandafter\def\csname pstat@abl.noweb.ife\endcsname{\ensuremath{-0.3}}
\expandafter\def\csname pstat@abl.noweb.ife.hi\endcsname{\ensuremath{+3.2}}
\expandafter\def\csname pstat@abl.noweb.ife.lo\endcsname{\ensuremath{-3.7}}
\expandafter\def\csname pstat@abl.noweb.ife.q\endcsname{$0.942$}
\expandafter\def\csname pstat@abl.noweb.jee\endcsname{\ensuremath{-0.5}}
\expandafter\def\csname pstat@abl.noweb.jee.hi\endcsname{\ensuremath{+1.4}}
\expandafter\def\csname pstat@abl.noweb.jee.lo\endcsname{\ensuremath{-2.5}}
\expandafter\def\csname pstat@abl.noweb.jee.q\endcsname{$0.916$}
\expandafter\def\csname pstat@abl.noweb.lcb\endcsname{\ensuremath{+1.4}}
\expandafter\def\csname pstat@abl.noweb.lcb.hi\endcsname{\ensuremath{+3.0}}
\expandafter\def\csname pstat@abl.noweb.lcb.lo\endcsname{\ensuremath{+0.0}}
\expandafter\def\csname pstat@abl.noweb.lcb.q\endcsname{$0.170$}
\expandafter\def\csname pstat@abl.noweb.m500\endcsname{\ensuremath{+17.5}}
\expandafter\def\csname pstat@abl.noweb.m500.hi\endcsname{\ensuremath{+21.4}}
\expandafter\def\csname pstat@abl.noweb.m500.lo\endcsname{\ensuremath{+13.8}}
\expandafter\def\csname pstat@abl.noweb.m500.q\endcsname{$<0.001$}
\expandafter\def\csname pstat@abl.noweb.mbpp\endcsname{\ensuremath{-0.1}}
\expandafter\def\csname pstat@abl.noweb.mbpp.hi\endcsname{\ensuremath{+3.1}}
\expandafter\def\csname pstat@abl.noweb.mbpp.lo\endcsname{\ensuremath{-3.4}}
\expandafter\def\csname pstat@abl.noweb.mbpp.q\endcsname{$0.942$}
\expandafter\def\csname pstat@abl.noweb.sft16k.suite\endcsname{\ensuremath{+2.5}}
\expandafter\def\csname pstat@abl.noweb.sft16k.suite.hi\endcsname{\ensuremath{+3.9}}
\expandafter\def\csname pstat@abl.noweb.sft16k.suite.lo\endcsname{\ensuremath{+1.1}}
\expandafter\def\csname pstat@abl.noweb.sft16k.suite.q\endcsname{$<0.001$}
\expandafter\def\csname pstat@abl.noweb.sft4k.suite\endcsname{\ensuremath{+1.2}}
\expandafter\def\csname pstat@abl.noweb.sft4k.suite.hi\endcsname{\ensuremath{+2.5}}
\expandafter\def\csname pstat@abl.noweb.sft4k.suite.lo\endcsname{\ensuremath{+0.0}}
\expandafter\def\csname pstat@abl.noweb.sft4k.suite.q\endcsname{$0.060$}
\expandafter\def\csname pstat@abl.noweb.suite.max\endcsname{\ensuremath{+10.0}}
\expandafter\def\csname pstat@abl.noweb.suite.min\endcsname{\ensuremath{+0.1}}
\expandafter\def\csname pstat@mc.comma.a24\endcsname{\ensuremath{+3.3}}
\expandafter\def\csname pstat@mc.comma.a24.hi\endcsname{\ensuremath{+10.0}}
\expandafter\def\csname pstat@mc.comma.a24.level\endcsname{0.0}
\expandafter\def\csname pstat@mc.comma.a24.lo\endcsname{\ensuremath{+0.0}}
\expandafter\def\csname pstat@mc.comma.a24.q\endcsname{$0.793$}
\expandafter\def\csname pstat@mc.comma.a25\endcsname{\ensuremath{+3.3}}
\expandafter\def\csname pstat@mc.comma.a25.hi\endcsname{\ensuremath{+10.0}}
\expandafter\def\csname pstat@mc.comma.a25.level\endcsname{0.0}
\expandafter\def\csname pstat@mc.comma.a25.lo\endcsname{\ensuremath{+0.0}}
\expandafter\def\csname pstat@mc.comma.a25.q\endcsname{$0.793$}
\expandafter\def\csname pstat@mc.comma.amc\endcsname{\ensuremath{+12.5}}
\expandafter\def\csname pstat@mc.comma.amc.hi\endcsname{\ensuremath{+22.5}}
\expandafter\def\csname pstat@mc.comma.amc.level\endcsname{2.5}
\expandafter\def\csname pstat@mc.comma.amc.lo\endcsname{\ensuremath{+2.5}}
\expandafter\def\csname pstat@mc.comma.amc.q\endcsname{$0.017$}
\expandafter\def\csname pstat@mc.comma.gpqa\endcsname{\ensuremath{+0.2}}
\expandafter\def\csname pstat@mc.comma.gpqa.hi\endcsname{\ensuremath{+8.2}}
\expandafter\def\csname pstat@mc.comma.gpqa.level\endcsname{23.2}
\expandafter\def\csname pstat@mc.comma.gpqa.lo\endcsname{\ensuremath{-7.9}}
\expandafter\def\csname pstat@mc.comma.gpqa.q\endcsname{$0.971$}
\expandafter\def\csname pstat@mc.comma.gsm8k\endcsname{\ensuremath{+44.7}}
\expandafter\def\csname pstat@mc.comma.gsm8k.hi\endcsname{\ensuremath{+47.5}}
\expandafter\def\csname pstat@mc.comma.gsm8k.level\endcsname{6.9}
\expandafter\def\csname pstat@mc.comma.gsm8k.lo\endcsname{\ensuremath{+41.9}}
\expandafter\def\csname pstat@mc.comma.gsm8k.q\endcsname{$<0.001$}
\expandafter\def\csname pstat@mc.comma.he\endcsname{\ensuremath{+37.6}}
\expandafter\def\csname pstat@mc.comma.he.hi\endcsname{\ensuremath{+45.3}}
\expandafter\def\csname pstat@mc.comma.he.level\endcsname{16.5}
\expandafter\def\csname pstat@mc.comma.he.lo\endcsname{\ensuremath{+29.9}}
\expandafter\def\csname pstat@mc.comma.he.q\endcsname{$<0.001$}
\expandafter\def\csname pstat@mc.comma.ife\endcsname{\ensuremath{+4.7}}
\expandafter\def\csname pstat@mc.comma.ife.hi\endcsname{\ensuremath{+8.6}}
\expandafter\def\csname pstat@mc.comma.ife.level\endcsname{47.2}
\expandafter\def\csname pstat@mc.comma.ife.lo\endcsname{\ensuremath{+0.7}}
\expandafter\def\csname pstat@mc.comma.ife.q\endcsname{$0.033$}
\expandafter\def\csname pstat@mc.comma.jee\endcsname{\ensuremath{+0.3}}
\expandafter\def\csname pstat@mc.comma.jee.hi\endcsname{\ensuremath{+2.0}}
\expandafter\def\csname pstat@mc.comma.jee.level\endcsname{4.8}
\expandafter\def\csname pstat@mc.comma.jee.lo\endcsname{\ensuremath{-1.3}}
\expandafter\def\csname pstat@mc.comma.jee.q\endcsname{$0.793$}
\expandafter\def\csname pstat@mc.comma.lcb\endcsname{\ensuremath{+9.5}}
\expandafter\def\csname pstat@mc.comma.lcb.hi\endcsname{\ensuremath{+12.6}}
\expandafter\def\csname pstat@mc.comma.lcb.level\endcsname{0.2}
\expandafter\def\csname pstat@mc.comma.lcb.lo\endcsname{\ensuremath{+6.6}}
\expandafter\def\csname pstat@mc.comma.lcb.q\endcsname{$<0.001$}
\expandafter\def\csname pstat@mc.comma.m500\endcsname{\ensuremath{+32.5}}
\expandafter\def\csname pstat@mc.comma.m500.hi\endcsname{\ensuremath{+36.7}}
\expandafter\def\csname pstat@mc.comma.m500.level\endcsname{2.5}
\expandafter\def\csname pstat@mc.comma.m500.lo\endcsname{\ensuremath{+28.3}}
\expandafter\def\csname pstat@mc.comma.m500.q\endcsname{$<0.001$}
\expandafter\def\csname pstat@mc.comma.mbpp\endcsname{\ensuremath{+15.2}}
\expandafter\def\csname pstat@mc.comma.mbpp.hi\endcsname{\ensuremath{+19.5}}
\expandafter\def\csname pstat@mc.comma.mbpp.level\endcsname{25.2}
\expandafter\def\csname pstat@mc.comma.mbpp.lo\endcsname{\ensuremath{+11.0}}
\expandafter\def\csname pstat@mc.comma.mbpp.q\endcsname{$<0.001$}
\expandafter\def\csname pstat@mc.dpo.comma.suite\endcsname{\ensuremath{+15.0}}
\expandafter\def\csname pstat@mc.dpo.comma.suite.hi\endcsname{\ensuremath{+16.7}}
\expandafter\def\csname pstat@mc.dpo.comma.suite.level\endcsname{12.0}
\expandafter\def\csname pstat@mc.dpo.comma.suite.lo\endcsname{\ensuremath{+13.3}}
\expandafter\def\csname pstat@mc.dpo.comma.suite.q\endcsname{$<0.001$}
\expandafter\def\csname pstat@mc.dpo.mv.suite.level\endcsname{26.9}
\expandafter\def\csname pstat@mc.dpo.nemotron.suite\endcsname{\ensuremath{+18.6}}
\expandafter\def\csname pstat@mc.dpo.nemotron.suite.hi\endcsname{\ensuremath{+20.4}}
\expandafter\def\csname pstat@mc.dpo.nemotron.suite.level\endcsname{8.3}
\expandafter\def\csname pstat@mc.dpo.nemotron.suite.lo\endcsname{\ensuremath{+16.8}}
\expandafter\def\csname pstat@mc.dpo.nemotron.suite.q\endcsname{$<0.001$}
\expandafter\def\csname pstat@mc.mv.a24.level\endcsname{3.3}
\expandafter\def\csname pstat@mc.mv.a25.level\endcsname{3.3}
\expandafter\def\csname pstat@mc.mv.amc.level\endcsname{15.0}
\expandafter\def\csname pstat@mc.mv.gpqa.level\endcsname{23.4}
\expandafter\def\csname pstat@mc.mv.gsm8k.level\endcsname{51.6}
\expandafter\def\csname pstat@mc.mv.he.level\endcsname{54.1}
\expandafter\def\csname pstat@mc.mv.ife.level\endcsname{51.9}
\expandafter\def\csname pstat@mc.mv.jee.level\endcsname{5.1}
\expandafter\def\csname pstat@mc.mv.lcb.level\endcsname{9.7}
\expandafter\def\csname pstat@mc.mv.m500.level\endcsname{35.0}
\expandafter\def\csname pstat@mc.mv.mbpp.level\endcsname{40.4}
\expandafter\def\csname pstat@mc.nemotron.a24\endcsname{\ensuremath{+3.3}}
\expandafter\def\csname pstat@mc.nemotron.a24.hi\endcsname{\ensuremath{+10.0}}
\expandafter\def\csname pstat@mc.nemotron.a24.level\endcsname{0.0}
\expandafter\def\csname pstat@mc.nemotron.a24.lo\endcsname{\ensuremath{+0.0}}
\expandafter\def\csname pstat@mc.nemotron.a24.q\endcsname{$0.792$}
\expandafter\def\csname pstat@mc.nemotron.a25\endcsname{\ensuremath{+3.3}}
\expandafter\def\csname pstat@mc.nemotron.a25.hi\endcsname{\ensuremath{+10.0}}
\expandafter\def\csname pstat@mc.nemotron.a25.level\endcsname{0.0}
\expandafter\def\csname pstat@mc.nemotron.a25.lo\endcsname{\ensuremath{+0.0}}
\expandafter\def\csname pstat@mc.nemotron.a25.q\endcsname{$0.792$}
\expandafter\def\csname pstat@mc.nemotron.amc\endcsname{\ensuremath{+15.0}}
\expandafter\def\csname pstat@mc.nemotron.amc.hi\endcsname{\ensuremath{+27.5}}
\expandafter\def\csname pstat@mc.nemotron.amc.level\endcsname{0.0}
\expandafter\def\csname pstat@mc.nemotron.amc.lo\endcsname{\ensuremath{+5.0}}
\expandafter\def\csname pstat@mc.nemotron.amc.q\endcsname{$0.003$}
\expandafter\def\csname pstat@mc.nemotron.gpqa\endcsname{\ensuremath{+1.2}}
\expandafter\def\csname pstat@mc.nemotron.gpqa.hi\endcsname{\ensuremath{+9.6}}
\expandafter\def\csname pstat@mc.nemotron.gpqa.level\endcsname{22.2}
\expandafter\def\csname pstat@mc.nemotron.gpqa.lo\endcsname{\ensuremath{-7.2}}
\expandafter\def\csname pstat@mc.nemotron.gpqa.q\endcsname{$0.792$}
\expandafter\def\csname pstat@mc.nemotron.gsm8k\endcsname{\ensuremath{+43.0}}
\expandafter\def\csname pstat@mc.nemotron.gsm8k.hi\endcsname{\ensuremath{+45.9}}
\expandafter\def\csname pstat@mc.nemotron.gsm8k.level\endcsname{8.6}
\expandafter\def\csname pstat@mc.nemotron.gsm8k.lo\endcsname{\ensuremath{+40.1}}
\expandafter\def\csname pstat@mc.nemotron.gsm8k.q\endcsname{$<0.001$}
\expandafter\def\csname pstat@mc.nemotron.he\endcsname{\ensuremath{+48.8}}
\expandafter\def\csname pstat@mc.nemotron.he.hi\endcsname{\ensuremath{+56.7}}
\expandafter\def\csname pstat@mc.nemotron.he.level\endcsname{5.3}
\expandafter\def\csname pstat@mc.nemotron.he.lo\endcsname{\ensuremath{+41.1}}
\expandafter\def\csname pstat@mc.nemotron.he.q\endcsname{$<0.001$}
\expandafter\def\csname pstat@mc.nemotron.ife\endcsname{\ensuremath{+9.0}}
\expandafter\def\csname pstat@mc.nemotron.ife.hi\endcsname{\ensuremath{+12.8}}
\expandafter\def\csname pstat@mc.nemotron.ife.level\endcsname{42.9}
\expandafter\def\csname pstat@mc.nemotron.ife.lo\endcsname{\ensuremath{+5.3}}
\expandafter\def\csname pstat@mc.nemotron.ife.q\endcsname{$<0.001$}
\expandafter\def\csname pstat@mc.nemotron.jee\endcsname{\ensuremath{+3.9}}
\expandafter\def\csname pstat@mc.nemotron.jee.hi\endcsname{\ensuremath{+5.6}}
\expandafter\def\csname pstat@mc.nemotron.jee.level\endcsname{1.2}
\expandafter\def\csname pstat@mc.nemotron.jee.lo\endcsname{\ensuremath{+2.4}}
\expandafter\def\csname pstat@mc.nemotron.jee.q\endcsname{$<0.001$}
\expandafter\def\csname pstat@mc.nemotron.lcb\endcsname{\ensuremath{+9.7}}
\expandafter\def\csname pstat@mc.nemotron.lcb.hi\endcsname{\ensuremath{+12.7}}
\expandafter\def\csname pstat@mc.nemotron.lcb.level\endcsname{0.0}
\expandafter\def\csname pstat@mc.nemotron.lcb.lo\endcsname{\ensuremath{+6.8}}
\expandafter\def\csname pstat@mc.nemotron.lcb.q\endcsname{$<0.001$}
\expandafter\def\csname pstat@mc.nemotron.m500\endcsname{\ensuremath{+32.1}}
\expandafter\def\csname pstat@mc.nemotron.m500.hi\endcsname{\ensuremath{+36.1}}
\expandafter\def\csname pstat@mc.nemotron.m500.level\endcsname{2.9}
\expandafter\def\csname pstat@mc.nemotron.m500.lo\endcsname{\ensuremath{+28.0}}
\expandafter\def\csname pstat@mc.nemotron.m500.q\endcsname{$<0.001$}
\expandafter\def\csname pstat@mc.nemotron.mbpp\endcsname{\ensuremath{+34.5}}
\expandafter\def\csname pstat@mc.nemotron.mbpp.hi\endcsname{\ensuremath{+38.9}}
\expandafter\def\csname pstat@mc.nemotron.mbpp.level\endcsname{5.9}
\expandafter\def\csname pstat@mc.nemotron.mbpp.lo\endcsname{\ensuremath{+30.2}}
\expandafter\def\csname pstat@mc.nemotron.mbpp.q\endcsname{$<0.001$}
\expandafter\def\csname pstat@mc.sft.comma.drop_code\endcsname{\ensuremath{+12.7}}
\expandafter\def\csname pstat@mc.sft.comma.drop_code.hi\endcsname{\ensuremath{+15.0}}
\expandafter\def\csname pstat@mc.sft.comma.drop_code.level\endcsname{10.9}
\expandafter\def\csname pstat@mc.sft.comma.drop_code.lo\endcsname{\ensuremath{+10.6}}
\expandafter\def\csname pstat@mc.sft.comma.drop_code.q\endcsname{$<0.001$}
\expandafter\def\csname pstat@mc.sft.comma.drop_instruction\endcsname{\ensuremath{+15.9}}
\expandafter\def\csname pstat@mc.sft.comma.drop_instruction.hi\endcsname{\ensuremath{+17.9}}
\expandafter\def\csname pstat@mc.sft.comma.drop_instruction.level\endcsname{8.2}
\expandafter\def\csname pstat@mc.sft.comma.drop_instruction.lo\endcsname{\ensuremath{+14.1}}
\expandafter\def\csname pstat@mc.sft.comma.drop_instruction.q\endcsname{$<0.001$}
\expandafter\def\csname pstat@mc.sft.comma.drop_math\endcsname{\ensuremath{+11.2}}
\expandafter\def\csname pstat@mc.sft.comma.drop_math.hi\endcsname{\ensuremath{+13.4}}
\expandafter\def\csname pstat@mc.sft.comma.drop_math.level\endcsname{19.5}
\expandafter\def\csname pstat@mc.sft.comma.drop_math.lo\endcsname{\ensuremath{+9.1}}
\expandafter\def\csname pstat@mc.sft.comma.drop_math.q\endcsname{$<0.001$}
\expandafter\def\csname pstat@mc.sft.comma.drop_science\endcsname{\ensuremath{+18.2}}
\expandafter\def\csname pstat@mc.sft.comma.drop_science.hi\endcsname{\ensuremath{+20.2}}
\expandafter\def\csname pstat@mc.sft.comma.drop_science.level\endcsname{11.2}
\expandafter\def\csname pstat@mc.sft.comma.drop_science.lo\endcsname{\ensuremath{+16.2}}
\expandafter\def\csname pstat@mc.sft.comma.drop_science.q\endcsname{$<0.001$}
\expandafter\def\csname pstat@mc.sft.comma.equal_domain\endcsname{\ensuremath{+11.2}}
\expandafter\def\csname pstat@mc.sft.comma.equal_domain.hi\endcsname{\ensuremath{+13.0}}
\expandafter\def\csname pstat@mc.sft.comma.equal_domain.level\endcsname{19.4}
\expandafter\def\csname pstat@mc.sft.comma.equal_domain.lo\endcsname{\ensuremath{+9.5}}
\expandafter\def\csname pstat@mc.sft.comma.equal_domain.q\endcsname{$<0.001$}
\expandafter\def\csname pstat@mc.sft.comma.suite\endcsname{\ensuremath{+14.9}}
\expandafter\def\csname pstat@mc.sft.comma.suite.hi\endcsname{\ensuremath{+16.7}}
\expandafter\def\csname pstat@mc.sft.comma.suite.level\endcsname{11.7}
\expandafter\def\csname pstat@mc.sft.comma.suite.lo\endcsname{\ensuremath{+13.2}}
\expandafter\def\csname pstat@mc.sft.comma.suite.q\endcsname{$<0.001$}
\expandafter\def\csname pstat@mc.sft.mv.drop_code.level\endcsname{23.6}
\expandafter\def\csname pstat@mc.sft.mv.drop_instruction.level\endcsname{24.1}
\expandafter\def\csname pstat@mc.sft.mv.drop_math.level\endcsname{30.8}
\expandafter\def\csname pstat@mc.sft.mv.drop_science.level\endcsname{29.4}
\expandafter\def\csname pstat@mc.sft.mv.equal_domain.level\endcsname{30.6}
\expandafter\def\csname pstat@mc.sft.mv.suite.level\endcsname{26.6}
\expandafter\def\csname pstat@mc.sft.nemotron.drop_code\endcsname{\ensuremath{+13.9}}
\expandafter\def\csname pstat@mc.sft.nemotron.drop_code.hi\endcsname{\ensuremath{+16.2}}
\expandafter\def\csname pstat@mc.sft.nemotron.drop_code.level\endcsname{9.7}
\expandafter\def\csname pstat@mc.sft.nemotron.drop_code.lo\endcsname{\ensuremath{+11.7}}
\expandafter\def\csname pstat@mc.sft.nemotron.drop_code.q\endcsname{$<0.001$}
\expandafter\def\csname pstat@mc.sft.nemotron.drop_instruction\endcsname{\ensuremath{+19.5}}
\expandafter\def\csname pstat@mc.sft.nemotron.drop_instruction.hi\endcsname{\ensuremath{+21.5}}
\expandafter\def\csname pstat@mc.sft.nemotron.drop_instruction.level\endcsname{4.6}
\expandafter\def\csname pstat@mc.sft.nemotron.drop_instruction.lo\endcsname{\ensuremath{+17.6}}
\expandafter\def\csname pstat@mc.sft.nemotron.drop_instruction.q\endcsname{$<0.001$}
\expandafter\def\csname pstat@mc.sft.nemotron.drop_math\endcsname{\ensuremath{+17.9}}
\expandafter\def\csname pstat@mc.sft.nemotron.drop_math.hi\endcsname{\ensuremath{+20.0}}
\expandafter\def\csname pstat@mc.sft.nemotron.drop_math.level\endcsname{12.9}
\expandafter\def\csname pstat@mc.sft.nemotron.drop_math.lo\endcsname{\ensuremath{+15.7}}
\expandafter\def\csname pstat@mc.sft.nemotron.drop_math.q\endcsname{$<0.001$}
\expandafter\def\csname pstat@mc.sft.nemotron.drop_science\endcsname{\ensuremath{+22.1}}
\expandafter\def\csname pstat@mc.sft.nemotron.drop_science.hi\endcsname{\ensuremath{+24.2}}
\expandafter\def\csname pstat@mc.sft.nemotron.drop_science.level\endcsname{7.3}
\expandafter\def\csname pstat@mc.sft.nemotron.drop_science.lo\endcsname{\ensuremath{+20.2}}
\expandafter\def\csname pstat@mc.sft.nemotron.drop_science.q\endcsname{$<0.001$}
\expandafter\def\csname pstat@mc.sft.nemotron.equal_domain\endcsname{\ensuremath{+15.5}}
\expandafter\def\csname pstat@mc.sft.nemotron.equal_domain.hi\endcsname{\ensuremath{+17.3}}
\expandafter\def\csname pstat@mc.sft.nemotron.equal_domain.level\endcsname{15.2}
\expandafter\def\csname pstat@mc.sft.nemotron.equal_domain.lo\endcsname{\ensuremath{+13.7}}
\expandafter\def\csname pstat@mc.sft.nemotron.equal_domain.q\endcsname{$<0.001$}
\expandafter\def\csname pstat@mc.sft.nemotron.suite\endcsname{\ensuremath{+18.5}}
\expandafter\def\csname pstat@mc.sft.nemotron.suite.hi\endcsname{\ensuremath{+20.4}}
\expandafter\def\csname pstat@mc.sft.nemotron.suite.level\endcsname{8.1}
\expandafter\def\csname pstat@mc.sft.nemotron.suite.lo\endcsname{\ensuremath{+16.7}}
\expandafter\def\csname pstat@mc.sft.nemotron.suite.q\endcsname{$<0.001$}
\expandafter\def\csname pstat@mc.sft.reweighted.lo.min\endcsname{\ensuremath{+9.1}}
\expandafter\def\csname pstat@mc.sft.reweighted.max\endcsname{\ensuremath{+22.1}}
\expandafter\def\csname pstat@mc.sft.reweighted.min\endcsname{\ensuremath{+11.2}}
\expandafter\def\csname pstat@mde.a24\endcsname{26}
\expandafter\def\csname pstat@mde.a24.baseline\endcsname{0.0}
\expandafter\def\csname pstat@mde.a25\endcsname{26}
\expandafter\def\csname pstat@mde.a25.baseline\endcsname{0.0}
\expandafter\def\csname pstat@mde.amc\endcsname{20}
\expandafter\def\csname pstat@mde.amc.baseline\endcsname{1.2}
\expandafter\def\csname pstat@mde.gpqa\endcsname{12}
\expandafter\def\csname pstat@mde.gpqa.baseline\endcsname{22.7}
\expandafter\def\csname pstat@mde.gsm8k\endcsname{4}
\expandafter\def\csname pstat@mde.gsm8k.baseline\endcsname{7.8}
\expandafter\def\csname pstat@mde.he\endcsname{11}
\expandafter\def\csname pstat@mde.he.baseline\endcsname{10.9}
\expandafter\def\csname pstat@mde.ife\endcsname{7}
\expandafter\def\csname pstat@mde.ife.baseline\endcsname{45.1}
\expandafter\def\csname pstat@mde.jee\endcsname{4}
\expandafter\def\csname pstat@mde.jee.baseline\endcsname{3.0}
\expandafter\def\csname pstat@mde.lcb\endcsname{2}
\expandafter\def\csname pstat@mde.lcb.baseline\endcsname{0.1}
\expandafter\def\csname pstat@mde.m500\endcsname{4}
\expandafter\def\csname pstat@mde.m500.baseline\endcsname{2.7}
\expandafter\def\csname pstat@mde.mbpp\endcsname{7}
\expandafter\def\csname pstat@mde.mbpp.baseline\endcsname{15.5}

\providecommand{\pfl}[1]{\ifcsname pfl@#1\endcsname\csname pfl@#1\endcsname\else\textbf{??#1??}\fi}
\expandafter\def\csname pfl@dom.code.16k.base\endcsname{\ensuremath{+23.9}}
\expandafter\def\csname pfl@dom.code.16k.dpo\endcsname{\ensuremath{+21.7}}
\expandafter\def\csname pfl@dom.code.16k.sft\endcsname{\ensuremath{+21.8}}
\expandafter\def\csname pfl@dom.code.4k.base\endcsname{\ensuremath{+18.7}}
\expandafter\def\csname pfl@dom.code.4k.dpo\endcsname{\ensuremath{+23.1}}
\expandafter\def\csname pfl@dom.code.4k.sft\endcsname{\ensuremath{+22.3}}
\expandafter\def\csname pfl@dom.instruction.16k.base\endcsname{\ensuremath{+9.5}}
\expandafter\def\csname pfl@dom.instruction.16k.dpo\endcsname{\ensuremath{+9.0}}
\expandafter\def\csname pfl@dom.instruction.16k.sft\endcsname{\ensuremath{+9.0}}
\expandafter\def\csname pfl@dom.instruction.4k.base\endcsname{\ensuremath{+1.4}}
\expandafter\def\csname pfl@dom.instruction.4k.dpo\endcsname{\ensuremath{+10.7}}
\expandafter\def\csname pfl@dom.instruction.4k.sft\endcsname{\ensuremath{+10.4}}
\expandafter\def\csname pfl@dom.math.16k.base\endcsname{\ensuremath{+21.8}}
\expandafter\def\csname pfl@dom.math.16k.dpo\endcsname{\ensuremath{+15.5}}
\expandafter\def\csname pfl@dom.math.16k.sft\endcsname{\ensuremath{+15.7}}
\expandafter\def\csname pfl@dom.math.4k.base\endcsname{\ensuremath{+23.6}}
\expandafter\def\csname pfl@dom.math.4k.dpo\endcsname{\ensuremath{+15.5}}
\expandafter\def\csname pfl@dom.math.4k.sft\endcsname{\ensuremath{+14.8}}
\expandafter\def\csname pfl@dom.science.16k.base\endcsname{\ensuremath{+1.9}}
\expandafter\def\csname pfl@dom.science.16k.dpo\endcsname{\ensuremath{+1.6}}
\expandafter\def\csname pfl@dom.science.16k.sft\endcsname{\ensuremath{+2.2}}
\expandafter\def\csname pfl@dom.science.4k.base\endcsname{\ensuremath{+4.2}}
\expandafter\def\csname pfl@dom.science.4k.dpo\endcsname{\ensuremath{+0.7}}
\expandafter\def\csname pfl@dom.science.4k.sft\endcsname{\ensuremath{+0.4}}
\expandafter\def\csname pfl@fl.comma.16k.base\endcsname{\ensuremath{+16.48}}
\expandafter\def\csname pfl@fl.comma.16k.base.ci\endcsname{\ensuremath{[+14.81, +18.30]}}
\expandafter\def\csname pfl@fl.comma.16k.base.q\endcsname{\ensuremath{q < 0.001}}
\expandafter\def\csname pfl@fl.comma.16k.dpo\endcsname{\ensuremath{+13.42}}
\expandafter\def\csname pfl@fl.comma.16k.dpo.ci\endcsname{\ensuremath{[+11.87, +14.95]}}
\expandafter\def\csname pfl@fl.comma.16k.dpo.q\endcsname{\ensuremath{q < 0.001}}
\expandafter\def\csname pfl@fl.comma.16k.sft\endcsname{\ensuremath{+13.55}}
\expandafter\def\csname pfl@fl.comma.16k.sft.ci\endcsname{\ensuremath{[+11.98, +15.11]}}
\expandafter\def\csname pfl@fl.comma.16k.sft.q\endcsname{\ensuremath{q < 0.001}}
\expandafter\def\csname pfl@fl.comma.4k.base\endcsname{\ensuremath{+20.08}}
\expandafter\def\csname pfl@fl.comma.4k.base.ci\endcsname{\ensuremath{[+18.22, +22.03]}}
\expandafter\def\csname pfl@fl.comma.4k.base.q\endcsname{\ensuremath{q < 0.001}}
\expandafter\def\csname pfl@fl.comma.4k.dpo\endcsname{\ensuremath{+15.20}}
\expandafter\def\csname pfl@fl.comma.4k.dpo.ci\endcsname{\ensuremath{[+13.61, +16.92]}}
\expandafter\def\csname pfl@fl.comma.4k.dpo.q\endcsname{\ensuremath{q < 0.001}}
\expandafter\def\csname pfl@fl.comma.4k.sft\endcsname{\ensuremath{+14.29}}
\expandafter\def\csname pfl@fl.comma.4k.sft.ci\endcsname{\ensuremath{[+12.88, +15.79]}}
\expandafter\def\csname pfl@fl.comma.4k.sft.q\endcsname{\ensuremath{q < 0.001}}
\expandafter\def\csname pfl@fl.fineweb.16k.base\endcsname{\ensuremath{+17.71}}
\expandafter\def\csname pfl@fl.fineweb.16k.base.ci\endcsname{\ensuremath{[+15.91, +19.50]}}
\expandafter\def\csname pfl@fl.fineweb.16k.base.q\endcsname{\ensuremath{q < 0.001}}
\expandafter\def\csname pfl@fl.fineweb.16k.dpo\endcsname{\ensuremath{+13.58}}
\expandafter\def\csname pfl@fl.fineweb.16k.dpo.ci\endcsname{\ensuremath{[+12.11, +15.02]}}
\expandafter\def\csname pfl@fl.fineweb.16k.dpo.q\endcsname{\ensuremath{q < 0.001}}
\expandafter\def\csname pfl@fl.fineweb.16k.sft\endcsname{\ensuremath{+14.58}}
\expandafter\def\csname pfl@fl.fineweb.16k.sft.ci\endcsname{\ensuremath{[+13.21, +16.07]}}
\expandafter\def\csname pfl@fl.fineweb.16k.sft.q\endcsname{\ensuremath{q < 0.001}}
\expandafter\def\csname pfl@fl.fineweb.4k.base\endcsname{\ensuremath{+18.67}}
\expandafter\def\csname pfl@fl.fineweb.4k.base.ci\endcsname{\ensuremath{[+16.89, +20.62]}}
\expandafter\def\csname pfl@fl.fineweb.4k.base.q\endcsname{\ensuremath{q < 0.001}}
\expandafter\def\csname pfl@fl.fineweb.4k.dpo\endcsname{\ensuremath{+15.38}}
\expandafter\def\csname pfl@fl.fineweb.4k.dpo.ci\endcsname{\ensuremath{[+13.91, +16.81]}}
\expandafter\def\csname pfl@fl.fineweb.4k.dpo.q\endcsname{\ensuremath{q < 0.001}}
\expandafter\def\csname pfl@fl.fineweb.4k.sft\endcsname{\ensuremath{+15.04}}
\expandafter\def\csname pfl@fl.fineweb.4k.sft.ci\endcsname{\ensuremath{[+13.67, +16.49]}}
\expandafter\def\csname pfl@fl.fineweb.4k.sft.q\endcsname{\ensuremath{q < 0.001}}
\expandafter\def\csname pfl@fl.max\endcsname{20.1}
\expandafter\def\csname pfl@fl.min\endcsname{9.8}
\expandafter\def\csname pfl@fl.mv.16k.base\endcsname{\ensuremath{+17.73}}
\expandafter\def\csname pfl@fl.mv.16k.base.ci\endcsname{\ensuremath{[+16.08, +19.45]}}
\expandafter\def\csname pfl@fl.mv.16k.base.q\endcsname{\ensuremath{q < 0.001}}
\expandafter\def\csname pfl@fl.mv.16k.dpo\endcsname{\ensuremath{+15.23}}
\expandafter\def\csname pfl@fl.mv.16k.dpo.ci\endcsname{\ensuremath{[+13.52, +17.01]}}
\expandafter\def\csname pfl@fl.mv.16k.dpo.q\endcsname{\ensuremath{q < 0.001}}
\expandafter\def\csname pfl@fl.mv.16k.sft\endcsname{\ensuremath{+15.09}}
\expandafter\def\csname pfl@fl.mv.16k.sft.ci\endcsname{\ensuremath{[+13.31, +16.95]}}
\expandafter\def\csname pfl@fl.mv.16k.sft.q\endcsname{\ensuremath{q < 0.001}}
\expandafter\def\csname pfl@fl.mv.4k.base\endcsname{\ensuremath{+9.78}}
\expandafter\def\csname pfl@fl.mv.4k.base.ci\endcsname{\ensuremath{[+8.40, +11.14]}}
\expandafter\def\csname pfl@fl.mv.4k.base.q\endcsname{\ensuremath{q < 0.001}}
\expandafter\def\csname pfl@fl.mv.4k.dpo\endcsname{\ensuremath{+12.38}}
\expandafter\def\csname pfl@fl.mv.4k.dpo.ci\endcsname{\ensuremath{[+10.68, +14.15]}}
\expandafter\def\csname pfl@fl.mv.4k.dpo.q\endcsname{\ensuremath{q < 0.001}}
\expandafter\def\csname pfl@fl.mv.4k.sft\endcsname{\ensuremath{+11.84}}
\expandafter\def\csname pfl@fl.mv.4k.sft.ci\endcsname{\ensuremath{[+10.17, +13.41]}}
\expandafter\def\csname pfl@fl.mv.4k.sft.q\endcsname{\ensuremath{q < 0.001}}
\expandafter\def\csname pfl@fl.n\endcsname{24}
\expandafter\def\csname pfl@fl.n.word\endcsname{twenty-four}
\expandafter\def\csname pfl@fl.nemotron.16k.base\endcsname{\ensuremath{+18.68}}
\expandafter\def\csname pfl@fl.nemotron.16k.base.ci\endcsname{\ensuremath{[+17.09, +20.35]}}
\expandafter\def\csname pfl@fl.nemotron.16k.base.q\endcsname{\ensuremath{q < 0.001}}
\expandafter\def\csname pfl@fl.nemotron.16k.dpo\endcsname{\ensuremath{+14.05}}
\expandafter\def\csname pfl@fl.nemotron.16k.dpo.ci\endcsname{\ensuremath{[+12.69, +15.43]}}
\expandafter\def\csname pfl@fl.nemotron.16k.dpo.q\endcsname{\ensuremath{q < 0.001}}
\expandafter\def\csname pfl@fl.nemotron.16k.sft\endcsname{\ensuremath{+13.98}}
\expandafter\def\csname pfl@fl.nemotron.16k.sft.ci\endcsname{\ensuremath{[+12.67, +15.28]}}
\expandafter\def\csname pfl@fl.nemotron.16k.sft.q\endcsname{\ensuremath{q < 0.001}}
\expandafter\def\csname pfl@fl.nemotron.4k.base\endcsname{\ensuremath{+18.28}}
\expandafter\def\csname pfl@fl.nemotron.4k.base.ci\endcsname{\ensuremath{[+16.55, +20.05]}}
\expandafter\def\csname pfl@fl.nemotron.4k.base.q\endcsname{\ensuremath{q < 0.001}}
\expandafter\def\csname pfl@fl.nemotron.4k.dpo\endcsname{\ensuremath{+14.76}}
\expandafter\def\csname pfl@fl.nemotron.4k.dpo.ci\endcsname{\ensuremath{[+13.37, +16.22]}}
\expandafter\def\csname pfl@fl.nemotron.4k.dpo.q\endcsname{\ensuremath{q < 0.001}}
\expandafter\def\csname pfl@fl.nemotron.4k.sft\endcsname{\ensuremath{+14.08}}
\expandafter\def\csname pfl@fl.nemotron.4k.sft.ci\endcsname{\ensuremath{[+12.61, +15.51]}}
\expandafter\def\csname pfl@fl.nemotron.4k.sft.q\endcsname{\ensuremath{q < 0.001}}
\expandafter\def\csname pfl@fl.q\endcsname{\ensuremath{q < 0.001}}
\expandafter\def\csname pfl@ifeval.post.n\endcsname{16}
\expandafter\def\csname pfl@ifeval.post.n.word\endcsname{sixteen}
\expandafter\def\csname pfl@ifeval.post.positive\endcsname{16}
\expandafter\def\csname pfl@ifeval.post.positive.word\endcsname{sixteen}
\expandafter\def\csname pfl@int.comma.16k.base\endcsname{\ensuremath{-1.72}}
\expandafter\def\csname pfl@int.comma.16k.base.ci\endcsname{\ensuremath{[-3.49, +0.08]}}
\expandafter\def\csname pfl@int.comma.16k.base.q\endcsname{\ensuremath{q = 0.148}}
\expandafter\def\csname pfl@int.comma.16k.dpo\endcsname{\ensuremath{-0.39}}
\expandafter\def\csname pfl@int.comma.16k.dpo.ci\endcsname{\ensuremath{[-2.16, +1.24]}}
\expandafter\def\csname pfl@int.comma.16k.dpo.q\endcsname{\ensuremath{q = 0.791}}
\expandafter\def\csname pfl@int.comma.16k.max\endcsname{\ensuremath{-0.4}}
\expandafter\def\csname pfl@int.comma.16k.min\endcsname{\ensuremath{-1.7}}
\expandafter\def\csname pfl@int.comma.16k.q\endcsname{\ensuremath{q \le 0.791}}
\expandafter\def\csname pfl@int.comma.16k.sft\endcsname{\ensuremath{-0.73}}
\expandafter\def\csname pfl@int.comma.16k.sft.ci\endcsname{\ensuremath{[-2.35, +0.86]}}
\expandafter\def\csname pfl@int.comma.16k.sft.q\endcsname{\ensuremath{q = 0.613}}
\expandafter\def\csname pfl@int.comma.4k.base\endcsname{\ensuremath{+1.60}}
\expandafter\def\csname pfl@int.comma.4k.base.ci\endcsname{\ensuremath{[-0.03, +3.33]}}
\expandafter\def\csname pfl@int.comma.4k.base.q\endcsname{\ensuremath{q = 0.148}}
\expandafter\def\csname pfl@int.comma.4k.dpo\endcsname{\ensuremath{+0.13}}
\expandafter\def\csname pfl@int.comma.4k.dpo.ci\endcsname{\ensuremath{[-1.53, +1.88]}}
\expandafter\def\csname pfl@int.comma.4k.dpo.q\endcsname{\ensuremath{q = 0.860}}
\expandafter\def\csname pfl@int.comma.4k.max\endcsname{1.6}
\expandafter\def\csname pfl@int.comma.4k.min\endcsname{\ensuremath{-0.3}}
\expandafter\def\csname pfl@int.comma.4k.q\endcsname{\ensuremath{q \le 0.860}}
\expandafter\def\csname pfl@int.comma.4k.sft\endcsname{\ensuremath{-0.26}}
\expandafter\def\csname pfl@int.comma.4k.sft.ci\endcsname{\ensuremath{[-1.93, +1.45]}}
\expandafter\def\csname pfl@int.comma.4k.sft.q\endcsname{\ensuremath{q = 0.836}}
\expandafter\def\csname pfl@int.mv.16k.base\endcsname{\ensuremath{-0.47}}
\expandafter\def\csname pfl@int.mv.16k.base.ci\endcsname{\ensuremath{[-2.43, +1.38]}}
\expandafter\def\csname pfl@int.mv.16k.base.q\endcsname{\ensuremath{q = 0.791}}
\expandafter\def\csname pfl@int.mv.16k.dpo\endcsname{\ensuremath{+1.42}}
\expandafter\def\csname pfl@int.mv.16k.dpo.ci\endcsname{\ensuremath{[-0.65, +3.45]}}
\expandafter\def\csname pfl@int.mv.16k.dpo.q\endcsname{\ensuremath{q = 0.339}}
\expandafter\def\csname pfl@int.mv.16k.max\endcsname{1.4}
\expandafter\def\csname pfl@int.mv.16k.min\endcsname{\ensuremath{-0.5}}
\expandafter\def\csname pfl@int.mv.16k.q\endcsname{\ensuremath{q \le 0.791}}
\expandafter\def\csname pfl@int.mv.16k.sft\endcsname{\ensuremath{+0.81}}
\expandafter\def\csname pfl@int.mv.16k.sft.ci\endcsname{\ensuremath{[-1.13, +2.79]}}
\expandafter\def\csname pfl@int.mv.16k.sft.q\endcsname{\ensuremath{q = 0.674}}
\expandafter\def\csname pfl@int.mv.4k.base\endcsname{\ensuremath{-8.70}}
\expandafter\def\csname pfl@int.mv.4k.base.ci\endcsname{\ensuremath{[-10.54, -6.88]}}
\expandafter\def\csname pfl@int.mv.4k.base.q\endcsname{\ensuremath{q = 0.006}}
\expandafter\def\csname pfl@int.mv.4k.dpo\endcsname{\ensuremath{-2.69}}
\expandafter\def\csname pfl@int.mv.4k.dpo.ci\endcsname{\ensuremath{[-4.48, -0.77]}}
\expandafter\def\csname pfl@int.mv.4k.dpo.q\endcsname{\ensuremath{q = 0.050}}
\expandafter\def\csname pfl@int.mv.4k.max\endcsname{\ensuremath{-2.7}}
\expandafter\def\csname pfl@int.mv.4k.min\endcsname{\ensuremath{-8.7}}
\expandafter\def\csname pfl@int.mv.4k.q\endcsname{\ensuremath{q \le 0.050}}
\expandafter\def\csname pfl@int.mv.4k.sft\endcsname{\ensuremath{-2.72}}
\expandafter\def\csname pfl@int.mv.4k.sft.ci\endcsname{\ensuremath{[-4.49, -1.03]}}
\expandafter\def\csname pfl@int.mv.4k.sft.q\endcsname{\ensuremath{q = 0.009}}
\expandafter\def\csname pfl@lang.comma.delta.16k\endcsname{\ensuremath{+4.9}}
\expandafter\def\csname pfl@lang.comma.delta.4k\endcsname{\ensuremath{+6.6}}
\expandafter\def\csname pfl@lang.comma.no.16k\endcsname{52.1}
\expandafter\def\csname pfl@lang.comma.no.4k\endcsname{50.0}
\expandafter\def\csname pfl@lang.comma.yes.16k\endcsname{57.0}
\expandafter\def\csname pfl@lang.comma.yes.4k\endcsname{56.6}
\expandafter\def\csname pfl@lang.fineweb.delta.16k\endcsname{\ensuremath{+5.3}}
\expandafter\def\csname pfl@lang.fineweb.delta.4k\endcsname{\ensuremath{+6.1}}
\expandafter\def\csname pfl@lang.fineweb.no.16k\endcsname{57.3}
\expandafter\def\csname pfl@lang.fineweb.no.4k\endcsname{56.7}
\expandafter\def\csname pfl@lang.fineweb.yes.16k\endcsname{62.6}
\expandafter\def\csname pfl@lang.fineweb.yes.4k\endcsname{62.8}
\expandafter\def\csname pfl@lang.gap.16k.max\endcsname{9.6}
\expandafter\def\csname pfl@lang.gap.16k.min\endcsname{5.5}
\expandafter\def\csname pfl@lang.gap.4k.max\endcsname{8.7}
\expandafter\def\csname pfl@lang.gap.4k.min\endcsname{6.2}
\expandafter\def\csname pfl@lang.mv.delta.16k\endcsname{\ensuremath{+4.1}}
\expandafter\def\csname pfl@lang.mv.delta.4k\endcsname{\ensuremath{+4.8}}
\expandafter\def\csname pfl@lang.mv.no.16k\endcsname{50.8}
\expandafter\def\csname pfl@lang.mv.no.4k\endcsname{51.0}
\expandafter\def\csname pfl@lang.mv.yes.16k\endcsname{55.0}
\expandafter\def\csname pfl@lang.mv.yes.4k\endcsname{55.8}
\expandafter\def\csname pfl@lang.nemotron.delta.16k\endcsname{\ensuremath{+0.5}}
\expandafter\def\csname pfl@lang.nemotron.delta.4k\endcsname{\ensuremath{+0.4}}
\expandafter\def\csname pfl@lang.nemotron.no.16k\endcsname{64.1}
\expandafter\def\csname pfl@lang.nemotron.no.4k\endcsname{64.2}
\expandafter\def\csname pfl@lang.nemotron.yes.16k\endcsname{64.6}
\expandafter\def\csname pfl@lang.nemotron.yes.4k\endcsname{64.6}
\expandafter\def\csname pfl@n.checkpoints\endcsname{48}
\expandafter\def\csname pfl@n.checkpoints.word\endcsname{forty-eight}
\expandafter\def\csname pfl@n.language\endcsname{16}
\expandafter\def\csname pfl@n.language.word\endcsname{sixteen}
\expandafter\def\csname pfl@n.runs\endcsname{8}
\expandafter\def\csname pfl@n.runs.word\endcsname{eight}
\expandafter\def\csname pfl@n.substrates\endcsname{4}
\expandafter\def\csname pfl@n.substrates.word\endcsname{four}
\expandafter\def\csname pfl@pair.mv-comma.16k.base\endcsname{\ensuremath{+1.52}}
\expandafter\def\csname pfl@pair.mv-comma.16k.base.ci\endcsname{\ensuremath{[-0.22, +3.32]}}
\expandafter\def\csname pfl@pair.mv-comma.16k.base.q\endcsname{\ensuremath{q = 0.111}}
\expandafter\def\csname pfl@pair.mv-comma.16k.dpo\endcsname{\ensuremath{+1.53}}
\expandafter\def\csname pfl@pair.mv-comma.16k.dpo.ci\endcsname{\ensuremath{[-0.13, +3.16]}}
\expandafter\def\csname pfl@pair.mv-comma.16k.dpo.q\endcsname{\ensuremath{q = 0.104}}
\expandafter\def\csname pfl@pair.mv-comma.16k.max\endcsname{1.5}
\expandafter\def\csname pfl@pair.mv-comma.16k.min\endcsname{1.4}
\expandafter\def\csname pfl@pair.mv-comma.16k.q\endcsname{\ensuremath{q \le 0.123}}
\expandafter\def\csname pfl@pair.mv-comma.16k.sft\endcsname{\ensuremath{+1.35}}
\expandafter\def\csname pfl@pair.mv-comma.16k.sft.ci\endcsname{\ensuremath{[-0.34, +3.13]}}
\expandafter\def\csname pfl@pair.mv-comma.16k.sft.q\endcsname{\ensuremath{q = 0.123}}
\expandafter\def\csname pfl@pair.mv-comma.4k.base\endcsname{\ensuremath{-10.38}}
\expandafter\def\csname pfl@pair.mv-comma.4k.base.ci\endcsname{\ensuremath{[-12.22, -8.53]}}
\expandafter\def\csname pfl@pair.mv-comma.4k.base.q\endcsname{\ensuremath{q = 0.003}}
\expandafter\def\csname pfl@pair.mv-comma.4k.dpo\endcsname{\ensuremath{-3.06}}
\expandafter\def\csname pfl@pair.mv-comma.4k.dpo.ci\endcsname{\ensuremath{[-4.76, -1.38]}}
\expandafter\def\csname pfl@pair.mv-comma.4k.dpo.q\endcsname{\ensuremath{q = 0.003}}
\expandafter\def\csname pfl@pair.mv-comma.4k.max\endcsname{\ensuremath{-2.7}}
\expandafter\def\csname pfl@pair.mv-comma.4k.min\endcsname{\ensuremath{-10.4}}
\expandafter\def\csname pfl@pair.mv-comma.4k.q\endcsname{\ensuremath{q \le 0.003}}
\expandafter\def\csname pfl@pair.mv-comma.4k.sft\endcsname{\ensuremath{-2.66}}
\expandafter\def\csname pfl@pair.mv-comma.4k.sft.ci\endcsname{\ensuremath{[-4.24, -1.12]}}
\expandafter\def\csname pfl@pair.mv-comma.4k.sft.q\endcsname{\ensuremath{q = 0.003}}
\expandafter\def\csname pfl@perm.16k.post.max\endcsname{5.1}
\expandafter\def\csname pfl@perm.16k.post.min\endcsname{3.0}
\expandafter\def\csname pfl@perm.16k.post.q\endcsname{\ensuremath{q < 0.001}}
\expandafter\def\csname pfl@perm.4k.post.max\endcsname{4.3}
\expandafter\def\csname pfl@perm.4k.post.min\endcsname{0.7}
\expandafter\def\csname pfl@perm.4k.post.q\endcsname{\ensuremath{q \le 0.407}}
\expandafter\def\csname pfl@perm.comma-fineweb.16k.base\endcsname{\ensuremath{+1.49}}
\expandafter\def\csname pfl@perm.comma-fineweb.16k.base.ci\endcsname{\ensuremath{[-0.16, +3.20]}}
\expandafter\def\csname pfl@perm.comma-fineweb.16k.base.q\endcsname{\ensuremath{q = 0.102}}
\expandafter\def\csname pfl@perm.comma-fineweb.16k.dpo\endcsname{\ensuremath{+3.58}}
\expandafter\def\csname pfl@perm.comma-fineweb.16k.dpo.ci\endcsname{\ensuremath{[+2.21, +5.02]}}
\expandafter\def\csname pfl@perm.comma-fineweb.16k.dpo.q\endcsname{\ensuremath{q < 0.001}}
\expandafter\def\csname pfl@perm.comma-fineweb.16k.sft\endcsname{\ensuremath{+3.02}}
\expandafter\def\csname pfl@perm.comma-fineweb.16k.sft.ci\endcsname{\ensuremath{[+1.56, +4.49]}}
\expandafter\def\csname pfl@perm.comma-fineweb.16k.sft.q\endcsname{\ensuremath{q < 0.001}}
\expandafter\def\csname pfl@perm.comma-fineweb.4k.base\endcsname{\ensuremath{+3.03}}
\expandafter\def\csname pfl@perm.comma-fineweb.4k.base.ci\endcsname{\ensuremath{[+1.34, +4.80]}}
\expandafter\def\csname pfl@perm.comma-fineweb.4k.base.q\endcsname{\ensuremath{q = 0.002}}
\expandafter\def\csname pfl@perm.comma-fineweb.4k.dpo\endcsname{\ensuremath{+4.32}}
\expandafter\def\csname pfl@perm.comma-fineweb.4k.dpo.ci\endcsname{\ensuremath{[+2.67, +6.08]}}
\expandafter\def\csname pfl@perm.comma-fineweb.4k.dpo.q\endcsname{\ensuremath{q < 0.001}}
\expandafter\def\csname pfl@perm.comma-fineweb.4k.sft\endcsname{\ensuremath{+3.37}}
\expandafter\def\csname pfl@perm.comma-fineweb.4k.sft.ci\endcsname{\ensuremath{[+1.68, +5.04]}}
\expandafter\def\csname pfl@perm.comma-fineweb.4k.sft.q\endcsname{\ensuremath{q < 0.001}}
\expandafter\def\csname pfl@perm.comma-nemotron.16k.base\endcsname{\ensuremath{+1.05}}
\expandafter\def\csname pfl@perm.comma-nemotron.16k.base.ci\endcsname{\ensuremath{[-0.73, +2.95]}}
\expandafter\def\csname pfl@perm.comma-nemotron.16k.base.q\endcsname{\ensuremath{q = 0.284}}
\expandafter\def\csname pfl@perm.comma-nemotron.16k.dpo\endcsname{\ensuremath{+3.00}}
\expandafter\def\csname pfl@perm.comma-nemotron.16k.dpo.ci\endcsname{\ensuremath{[+1.46, +4.43]}}
\expandafter\def\csname pfl@perm.comma-nemotron.16k.dpo.q\endcsname{\ensuremath{q < 0.001}}
\expandafter\def\csname pfl@perm.comma-nemotron.16k.sft\endcsname{\ensuremath{+3.20}}
\expandafter\def\csname pfl@perm.comma-nemotron.16k.sft.ci\endcsname{\ensuremath{[+1.74, +4.60]}}
\expandafter\def\csname pfl@perm.comma-nemotron.16k.sft.q\endcsname{\ensuremath{q < 0.001}}
\expandafter\def\csname pfl@perm.comma-nemotron.4k.base\endcsname{\ensuremath{+5.36}}
\expandafter\def\csname pfl@perm.comma-nemotron.4k.base.ci\endcsname{\ensuremath{[+3.59, +7.22]}}
\expandafter\def\csname pfl@perm.comma-nemotron.4k.base.q\endcsname{\ensuremath{q < 0.001}}
\expandafter\def\csname pfl@perm.comma-nemotron.4k.dpo\endcsname{\ensuremath{+3.89}}
\expandafter\def\csname pfl@perm.comma-nemotron.4k.dpo.ci\endcsname{\ensuremath{[+2.26, +5.49]}}
\expandafter\def\csname pfl@perm.comma-nemotron.4k.dpo.q\endcsname{\ensuremath{q < 0.001}}
\expandafter\def\csname pfl@perm.comma-nemotron.4k.sft\endcsname{\ensuremath{+3.50}}
\expandafter\def\csname pfl@perm.comma-nemotron.4k.sft.ci\endcsname{\ensuremath{[+1.80, +5.30]}}
\expandafter\def\csname pfl@perm.comma-nemotron.4k.sft.q\endcsname{\ensuremath{q < 0.001}}
\expandafter\def\csname pfl@perm.comma.16k.max\endcsname{3.6}
\expandafter\def\csname pfl@perm.comma.16k.min\endcsname{1.1}
\expandafter\def\csname pfl@perm.comma.16k.post.max\endcsname{3.6}
\expandafter\def\csname pfl@perm.comma.16k.post.min\endcsname{3.0}
\expandafter\def\csname pfl@perm.comma.16k.post.q\endcsname{\ensuremath{q < 0.001}}
\expandafter\def\csname pfl@perm.comma.16k.q\endcsname{\ensuremath{q \le 0.284}}
\expandafter\def\csname pfl@perm.comma.4k.max\endcsname{5.4}
\expandafter\def\csname pfl@perm.comma.4k.min\endcsname{3.0}
\expandafter\def\csname pfl@perm.comma.4k.post.max\endcsname{4.3}
\expandafter\def\csname pfl@perm.comma.4k.post.min\endcsname{3.4}
\expandafter\def\csname pfl@perm.comma.4k.post.q\endcsname{\ensuremath{q < 0.001}}
\expandafter\def\csname pfl@perm.comma.4k.q\endcsname{\ensuremath{q \le 0.002}}
\expandafter\def\csname pfl@perm.comma.post.max\endcsname{4.3}
\expandafter\def\csname pfl@perm.comma.post.min\endcsname{3.0}
\expandafter\def\csname pfl@perm.comma.post.q\endcsname{\ensuremath{q < 0.001}}
\expandafter\def\csname pfl@perm.mv-fineweb.16k.base\endcsname{\ensuremath{+3.01}}
\expandafter\def\csname pfl@perm.mv-fineweb.16k.base.ci\endcsname{\ensuremath{[+1.09, +4.90]}}
\expandafter\def\csname pfl@perm.mv-fineweb.16k.base.q\endcsname{\ensuremath{q = 0.007}}
\expandafter\def\csname pfl@perm.mv-fineweb.16k.dpo\endcsname{\ensuremath{+5.11}}
\expandafter\def\csname pfl@perm.mv-fineweb.16k.dpo.ci\endcsname{\ensuremath{[+3.40, +6.84]}}
\expandafter\def\csname pfl@perm.mv-fineweb.16k.dpo.q\endcsname{\ensuremath{q < 0.001}}
\expandafter\def\csname pfl@perm.mv-fineweb.16k.sft\endcsname{\ensuremath{+4.38}}
\expandafter\def\csname pfl@perm.mv-fineweb.16k.sft.ci\endcsname{\ensuremath{[+2.59, +6.16]}}
\expandafter\def\csname pfl@perm.mv-fineweb.16k.sft.q\endcsname{\ensuremath{q < 0.001}}
\expandafter\def\csname pfl@perm.mv-fineweb.4k.base\endcsname{\ensuremath{-7.35}}
\expandafter\def\csname pfl@perm.mv-fineweb.4k.base.ci\endcsname{\ensuremath{[-9.29, -5.49]}}
\expandafter\def\csname pfl@perm.mv-fineweb.4k.base.q\endcsname{\ensuremath{q < 0.001}}
\expandafter\def\csname pfl@perm.mv-fineweb.4k.dpo\endcsname{\ensuremath{+1.26}}
\expandafter\def\csname pfl@perm.mv-fineweb.4k.dpo.ci\endcsname{\ensuremath{[-0.51, +3.15]}}
\expandafter\def\csname pfl@perm.mv-fineweb.4k.dpo.q\endcsname{\ensuremath{q = 0.223}}
\expandafter\def\csname pfl@perm.mv-fineweb.4k.sft\endcsname{\ensuremath{+0.71}}
\expandafter\def\csname pfl@perm.mv-fineweb.4k.sft.ci\endcsname{\ensuremath{[-0.93, +2.28]}}
\expandafter\def\csname pfl@perm.mv-fineweb.4k.sft.q\endcsname{\ensuremath{q = 0.407}}
\expandafter\def\csname pfl@perm.mv-nemotron.16k.base\endcsname{\ensuremath{+2.58}}
\expandafter\def\csname pfl@perm.mv-nemotron.16k.base.ci\endcsname{\ensuremath{[+0.83, +4.29]}}
\expandafter\def\csname pfl@perm.mv-nemotron.16k.base.q\endcsname{\ensuremath{q = 0.006}}
\expandafter\def\csname pfl@perm.mv-nemotron.16k.dpo\endcsname{\ensuremath{+4.53}}
\expandafter\def\csname pfl@perm.mv-nemotron.16k.dpo.ci\endcsname{\ensuremath{[+2.55, +6.34]}}
\expandafter\def\csname pfl@perm.mv-nemotron.16k.dpo.q\endcsname{\ensuremath{q < 0.001}}
\expandafter\def\csname pfl@perm.mv-nemotron.16k.sft\endcsname{\ensuremath{+4.55}}
\expandafter\def\csname pfl@perm.mv-nemotron.16k.sft.ci\endcsname{\ensuremath{[+2.83, +6.39]}}
\expandafter\def\csname pfl@perm.mv-nemotron.16k.sft.q\endcsname{\ensuremath{q < 0.001}}
\expandafter\def\csname pfl@perm.mv-nemotron.4k.base\endcsname{\ensuremath{-5.02}}
\expandafter\def\csname pfl@perm.mv-nemotron.4k.base.ci\endcsname{\ensuremath{[-6.94, -3.06]}}
\expandafter\def\csname pfl@perm.mv-nemotron.4k.base.q\endcsname{\ensuremath{q < 0.001}}
\expandafter\def\csname pfl@perm.mv-nemotron.4k.dpo\endcsname{\ensuremath{+0.83}}
\expandafter\def\csname pfl@perm.mv-nemotron.4k.dpo.ci\endcsname{\ensuremath{[-0.82, +2.56]}}
\expandafter\def\csname pfl@perm.mv-nemotron.4k.dpo.q\endcsname{\ensuremath{q = 0.350}}
\expandafter\def\csname pfl@perm.mv-nemotron.4k.sft\endcsname{\ensuremath{+0.84}}
\expandafter\def\csname pfl@perm.mv-nemotron.4k.sft.ci\endcsname{\ensuremath{[-0.93, +2.54]}}
\expandafter\def\csname pfl@perm.mv-nemotron.4k.sft.q\endcsname{\ensuremath{q = 0.406}}
\expandafter\def\csname pfl@perm.mv.16k.max\endcsname{5.1}
\expandafter\def\csname pfl@perm.mv.16k.min\endcsname{2.6}
\expandafter\def\csname pfl@perm.mv.16k.post.max\endcsname{5.1}
\expandafter\def\csname pfl@perm.mv.16k.post.min\endcsname{4.4}
\expandafter\def\csname pfl@perm.mv.16k.post.q\endcsname{\ensuremath{q < 0.001}}
\expandafter\def\csname pfl@perm.mv.16k.q\endcsname{\ensuremath{q \le 0.007}}
\expandafter\def\csname pfl@perm.mv.4k.max\endcsname{1.3}
\expandafter\def\csname pfl@perm.mv.4k.min\endcsname{\ensuremath{-7.4}}
\expandafter\def\csname pfl@perm.mv.4k.post.max\endcsname{1.3}
\expandafter\def\csname pfl@perm.mv.4k.post.min\endcsname{0.7}
\expandafter\def\csname pfl@perm.mv.4k.post.q\endcsname{\ensuremath{q \le 0.407}}
\expandafter\def\csname pfl@perm.mv.4k.q\endcsname{\ensuremath{q \le 0.407}}
\expandafter\def\csname pfl@perm.mv.post.max\endcsname{5.1}
\expandafter\def\csname pfl@perm.mv.post.min\endcsname{0.7}
\expandafter\def\csname pfl@perm.mv.post.q\endcsname{\ensuremath{q \le 0.407}}
\expandafter\def\csname pfl@suite.comma.delta.16k.base\endcsname{\ensuremath{+16.5}}
\expandafter\def\csname pfl@suite.comma.delta.16k.dpo\endcsname{\ensuremath{+13.4}}
\expandafter\def\csname pfl@suite.comma.delta.16k.sft\endcsname{\ensuremath{+13.5}}
\expandafter\def\csname pfl@suite.comma.delta.4k.base\endcsname{\ensuremath{+20.1}}
\expandafter\def\csname pfl@suite.comma.delta.4k.dpo\endcsname{\ensuremath{+15.2}}
\expandafter\def\csname pfl@suite.comma.delta.4k.sft\endcsname{\ensuremath{+14.3}}
\expandafter\def\csname pfl@suite.comma.no.16k.base\endcsname{11.1}
\expandafter\def\csname pfl@suite.comma.no.16k.dpo\endcsname{12.0}
\expandafter\def\csname pfl@suite.comma.no.16k.sft\endcsname{11.7}
\expandafter\def\csname pfl@suite.comma.no.4k.base\endcsname{7.3}
\expandafter\def\csname pfl@suite.comma.no.4k.dpo\endcsname{11.5}
\expandafter\def\csname pfl@suite.comma.no.4k.sft\endcsname{11.1}
\expandafter\def\csname pfl@suite.comma.yes.16k.base\endcsname{27.5}
\expandafter\def\csname pfl@suite.comma.yes.16k.dpo\endcsname{25.4}
\expandafter\def\csname pfl@suite.comma.yes.16k.sft\endcsname{25.3}
\expandafter\def\csname pfl@suite.comma.yes.4k.base\endcsname{27.4}
\expandafter\def\csname pfl@suite.comma.yes.4k.dpo\endcsname{26.7}
\expandafter\def\csname pfl@suite.comma.yes.4k.sft\endcsname{25.4}
\expandafter\def\csname pfl@suite.fineweb.delta.16k.base\endcsname{\ensuremath{+17.7}}
\expandafter\def\csname pfl@suite.fineweb.delta.16k.dpo\endcsname{\ensuremath{+13.6}}
\expandafter\def\csname pfl@suite.fineweb.delta.16k.sft\endcsname{\ensuremath{+14.6}}
\expandafter\def\csname pfl@suite.fineweb.delta.4k.base\endcsname{\ensuremath{+18.7}}
\expandafter\def\csname pfl@suite.fineweb.delta.4k.dpo\endcsname{\ensuremath{+15.4}}
\expandafter\def\csname pfl@suite.fineweb.delta.4k.sft\endcsname{\ensuremath{+15.0}}
\expandafter\def\csname pfl@suite.fineweb.no.16k.base\endcsname{8.3}
\expandafter\def\csname pfl@suite.fineweb.no.16k.dpo\endcsname{8.2}
\expandafter\def\csname pfl@suite.fineweb.no.16k.sft\endcsname{7.7}
\expandafter\def\csname pfl@suite.fineweb.no.4k.base\endcsname{5.7}
\expandafter\def\csname pfl@suite.fineweb.no.4k.dpo\endcsname{7.0}
\expandafter\def\csname pfl@suite.fineweb.no.4k.sft\endcsname{6.9}
\expandafter\def\csname pfl@suite.fineweb.yes.16k.base\endcsname{26.0}
\expandafter\def\csname pfl@suite.fineweb.yes.16k.dpo\endcsname{21.8}
\expandafter\def\csname pfl@suite.fineweb.yes.16k.sft\endcsname{22.2}
\expandafter\def\csname pfl@suite.fineweb.yes.4k.base\endcsname{24.4}
\expandafter\def\csname pfl@suite.fineweb.yes.4k.dpo\endcsname{22.4}
\expandafter\def\csname pfl@suite.fineweb.yes.4k.sft\endcsname{22.0}
\expandafter\def\csname pfl@suite.mv.delta.16k.base\endcsname{\ensuremath{+17.7}}
\expandafter\def\csname pfl@suite.mv.delta.16k.dpo\endcsname{\ensuremath{+15.2}}
\expandafter\def\csname pfl@suite.mv.delta.16k.sft\endcsname{\ensuremath{+15.1}}
\expandafter\def\csname pfl@suite.mv.delta.4k.base\endcsname{\ensuremath{+9.8}}
\expandafter\def\csname pfl@suite.mv.delta.4k.dpo\endcsname{\ensuremath{+12.4}}
\expandafter\def\csname pfl@suite.mv.delta.4k.sft\endcsname{\ensuremath{+11.8}}
\expandafter\def\csname pfl@suite.mv.no.16k.base\endcsname{11.3}
\expandafter\def\csname pfl@suite.mv.no.16k.dpo\endcsname{11.7}
\expandafter\def\csname pfl@suite.mv.no.16k.sft\endcsname{11.5}
\expandafter\def\csname pfl@suite.mv.no.4k.base\endcsname{7.3}
\expandafter\def\csname pfl@suite.mv.no.4k.dpo\endcsname{11.2}
\expandafter\def\csname pfl@suite.mv.no.4k.sft\endcsname{10.9}
\expandafter\def\csname pfl@suite.mv.yes.16k.base\endcsname{29.1}
\expandafter\def\csname pfl@suite.mv.yes.16k.dpo\endcsname{26.9}
\expandafter\def\csname pfl@suite.mv.yes.16k.sft\endcsname{26.6}
\expandafter\def\csname pfl@suite.mv.yes.4k.base\endcsname{17.0}
\expandafter\def\csname pfl@suite.mv.yes.4k.dpo\endcsname{23.6}
\expandafter\def\csname pfl@suite.mv.yes.4k.sft\endcsname{22.7}
\expandafter\def\csname pfl@suite.nemotron.delta.16k.base\endcsname{\ensuremath{+18.7}}
\expandafter\def\csname pfl@suite.nemotron.delta.16k.dpo\endcsname{\ensuremath{+14.0}}
\expandafter\def\csname pfl@suite.nemotron.delta.16k.sft\endcsname{\ensuremath{+14.0}}
\expandafter\def\csname pfl@suite.nemotron.delta.4k.base\endcsname{\ensuremath{+18.3}}
\expandafter\def\csname pfl@suite.nemotron.delta.4k.dpo\endcsname{\ensuremath{+14.8}}
\expandafter\def\csname pfl@suite.nemotron.delta.4k.sft\endcsname{\ensuremath{+14.1}}
\expandafter\def\csname pfl@suite.nemotron.no.16k.base\endcsname{7.8}
\expandafter\def\csname pfl@suite.nemotron.no.16k.dpo\endcsname{8.3}
\expandafter\def\csname pfl@suite.nemotron.no.16k.sft\endcsname{8.1}
\expandafter\def\csname pfl@suite.nemotron.no.4k.base\endcsname{3.8}
\expandafter\def\csname pfl@suite.nemotron.no.4k.dpo\endcsname{8.0}
\expandafter\def\csname pfl@suite.nemotron.no.4k.sft\endcsname{7.8}
\expandafter\def\csname pfl@suite.nemotron.yes.16k.base\endcsname{26.5}
\expandafter\def\csname pfl@suite.nemotron.yes.16k.dpo\endcsname{22.4}
\expandafter\def\csname pfl@suite.nemotron.yes.16k.sft\endcsname{22.1}
\expandafter\def\csname pfl@suite.nemotron.yes.4k.base\endcsname{22.1}
\expandafter\def\csname pfl@suite.nemotron.yes.4k.dpo\endcsname{22.8}
\expandafter\def\csname pfl@suite.nemotron.yes.4k.sft\endcsname{21.9}

\providecommand{\pold}[1]{\ifcsname pold@#1\endcsname\csname pold@#1\endcsname\else\textbf{??#1??}\fi}
\expandafter\def\csname pold@abl.mv100.16k.a24.max\endcsname{0.0}
\expandafter\def\csname pold@abl.mv100.16k.a24.min\endcsname{0.0}
\expandafter\def\csname pold@abl.mv100.16k.a25.max\endcsname{0.0}
\expandafter\def\csname pold@abl.mv100.16k.a25.min\endcsname{0.0}
\expandafter\def\csname pold@abl.mv100.16k.amc.max\endcsname{9.2}
\expandafter\def\csname pold@abl.mv100.16k.amc.min\endcsname{0.0}
\expandafter\def\csname pold@abl.mv100.16k.avg.max\endcsname{21.6}
\expandafter\def\csname pold@abl.mv100.16k.avg.min\endcsname{17.1}
\expandafter\def\csname pold@abl.mv100.16k.base.a24\endcsname{0.0}
\expandafter\def\csname pold@abl.mv100.16k.base.a24.sd\endcsname{0.00}
\expandafter\def\csname pold@abl.mv100.16k.base.a25\endcsname{0.0}
\expandafter\def\csname pold@abl.mv100.16k.base.a25.sd\endcsname{0.00}
\expandafter\def\csname pold@abl.mv100.16k.base.amc\endcsname{9.2}
\expandafter\def\csname pold@abl.mv100.16k.base.amc.sd\endcsname{1.44}
\expandafter\def\csname pold@abl.mv100.16k.base.avg\endcsname{21.6}
\expandafter\def\csname pold@abl.mv100.16k.base.avg.sd\endcsname{0.10}
\expandafter\def\csname pold@abl.mv100.16k.base.gpqa\endcsname{24.9}
\expandafter\def\csname pold@abl.mv100.16k.base.gpqa.sd\endcsname{0.29}
\expandafter\def\csname pold@abl.mv100.16k.base.gsm8k\endcsname{40.3}
\expandafter\def\csname pold@abl.mv100.16k.base.gsm8k.sd\endcsname{0.00}
\expandafter\def\csname pold@abl.mv100.16k.base.he\endcsname{37.8}
\expandafter\def\csname pold@abl.mv100.16k.base.he.sd\endcsname{0.00}
\expandafter\def\csname pold@abl.mv100.16k.base.ife\endcsname{44.0}
\expandafter\def\csname pold@abl.mv100.16k.base.ife.sd\endcsname{0.40}
\expandafter\def\csname pold@abl.mv100.16k.base.jee\endcsname{8.6}
\expandafter\def\csname pold@abl.mv100.16k.base.jee.sd\endcsname{0.18}
\expandafter\def\csname pold@abl.mv100.16k.base.lcb\endcsname{3.8}
\expandafter\def\csname pold@abl.mv100.16k.base.lcb.sd\endcsname{0.27}
\expandafter\def\csname pold@abl.mv100.16k.base.m500\endcsname{33.9}
\expandafter\def\csname pold@abl.mv100.16k.base.m500.sd\endcsname{0.12}
\expandafter\def\csname pold@abl.mv100.16k.base.mbpp\endcsname{35.1}
\expandafter\def\csname pold@abl.mv100.16k.base.mbpp.sd\endcsname{0.31}
\expandafter\def\csname pold@abl.mv100.16k.dpo.a24\endcsname{0.0}
\expandafter\def\csname pold@abl.mv100.16k.dpo.a24.sd\endcsname{0.00}
\expandafter\def\csname pold@abl.mv100.16k.dpo.a25\endcsname{0.0}
\expandafter\def\csname pold@abl.mv100.16k.dpo.a25.sd\endcsname{0.00}
\expandafter\def\csname pold@abl.mv100.16k.dpo.amc\endcsname{0.0}
\expandafter\def\csname pold@abl.mv100.16k.dpo.amc.sd\endcsname{0.00}
\expandafter\def\csname pold@abl.mv100.16k.dpo.avg\endcsname{17.4}
\expandafter\def\csname pold@abl.mv100.16k.dpo.avg.sd\endcsname{0.05}
\expandafter\def\csname pold@abl.mv100.16k.dpo.gpqa\endcsname{23.7}
\expandafter\def\csname pold@abl.mv100.16k.dpo.gpqa.sd\endcsname{0.00}
\expandafter\def\csname pold@abl.mv100.16k.dpo.gsm8k\endcsname{37.1}
\expandafter\def\csname pold@abl.mv100.16k.dpo.gsm8k.sd\endcsname{0.00}
\expandafter\def\csname pold@abl.mv100.16k.dpo.he\endcsname{40.9}
\expandafter\def\csname pold@abl.mv100.16k.dpo.he.sd\endcsname{0.00}
\expandafter\def\csname pold@abl.mv100.16k.dpo.ife\endcsname{45.0}
\expandafter\def\csname pold@abl.mv100.16k.dpo.ife.sd\endcsname{0.20}
\expandafter\def\csname pold@abl.mv100.16k.dpo.jee\endcsname{3.7}
\expandafter\def\csname pold@abl.mv100.16k.dpo.jee.sd\endcsname{0.34}
\expandafter\def\csname pold@abl.mv100.16k.dpo.lcb\endcsname{0.4}
\expandafter\def\csname pold@abl.mv100.16k.dpo.lcb.sd\endcsname{0.16}
\expandafter\def\csname pold@abl.mv100.16k.dpo.m500\endcsname{5.2}
\expandafter\def\csname pold@abl.mv100.16k.dpo.m500.sd\endcsname{0.00}
\expandafter\def\csname pold@abl.mv100.16k.dpo.mbpp\endcsname{35.5}
\expandafter\def\csname pold@abl.mv100.16k.dpo.mbpp.sd\endcsname{0.42}
\expandafter\def\csname pold@abl.mv100.16k.gpqa.max\endcsname{24.9}
\expandafter\def\csname pold@abl.mv100.16k.gpqa.min\endcsname{23.7}
\expandafter\def\csname pold@abl.mv100.16k.gsm8k.max\endcsname{40.3}
\expandafter\def\csname pold@abl.mv100.16k.gsm8k.min\endcsname{36.6}
\expandafter\def\csname pold@abl.mv100.16k.he.max\endcsname{40.9}
\expandafter\def\csname pold@abl.mv100.16k.he.min\endcsname{37.8}
\expandafter\def\csname pold@abl.mv100.16k.ife.max\endcsname{45.0}
\expandafter\def\csname pold@abl.mv100.16k.ife.min\endcsname{43.8}
\expandafter\def\csname pold@abl.mv100.16k.jee.max\endcsname{8.6}
\expandafter\def\csname pold@abl.mv100.16k.jee.min\endcsname{3.7}
\expandafter\def\csname pold@abl.mv100.16k.lcb.max\endcsname{3.8}
\expandafter\def\csname pold@abl.mv100.16k.lcb.min\endcsname{0.4}
\expandafter\def\csname pold@abl.mv100.16k.m500.max\endcsname{33.9}
\expandafter\def\csname pold@abl.mv100.16k.m500.min\endcsname{5.2}
\expandafter\def\csname pold@abl.mv100.16k.mbpp.max\endcsname{35.5}
\expandafter\def\csname pold@abl.mv100.16k.mbpp.min\endcsname{34.8}
\expandafter\def\csname pold@abl.mv100.16k.post.a24.max\endcsname{0.0}
\expandafter\def\csname pold@abl.mv100.16k.post.a24.min\endcsname{0.0}
\expandafter\def\csname pold@abl.mv100.16k.post.a25.max\endcsname{0.0}
\expandafter\def\csname pold@abl.mv100.16k.post.a25.min\endcsname{0.0}
\expandafter\def\csname pold@abl.mv100.16k.post.amc.max\endcsname{0.0}
\expandafter\def\csname pold@abl.mv100.16k.post.amc.min\endcsname{0.0}
\expandafter\def\csname pold@abl.mv100.16k.post.avg.max\endcsname{17.4}
\expandafter\def\csname pold@abl.mv100.16k.post.avg.min\endcsname{17.1}
\expandafter\def\csname pold@abl.mv100.16k.post.gpqa.max\endcsname{24.2}
\expandafter\def\csname pold@abl.mv100.16k.post.gpqa.min\endcsname{23.7}
\expandafter\def\csname pold@abl.mv100.16k.post.gsm8k.max\endcsname{37.1}
\expandafter\def\csname pold@abl.mv100.16k.post.gsm8k.min\endcsname{36.6}
\expandafter\def\csname pold@abl.mv100.16k.post.he.max\endcsname{40.9}
\expandafter\def\csname pold@abl.mv100.16k.post.he.min\endcsname{38.4}
\expandafter\def\csname pold@abl.mv100.16k.post.ife.max\endcsname{45.0}
\expandafter\def\csname pold@abl.mv100.16k.post.ife.min\endcsname{43.8}
\expandafter\def\csname pold@abl.mv100.16k.post.jee.max\endcsname{4.1}
\expandafter\def\csname pold@abl.mv100.16k.post.jee.min\endcsname{3.7}
\expandafter\def\csname pold@abl.mv100.16k.post.lcb.max\endcsname{0.5}
\expandafter\def\csname pold@abl.mv100.16k.post.lcb.min\endcsname{0.4}
\expandafter\def\csname pold@abl.mv100.16k.post.m500.max\endcsname{5.3}
\expandafter\def\csname pold@abl.mv100.16k.post.m500.min\endcsname{5.2}
\expandafter\def\csname pold@abl.mv100.16k.post.mbpp.max\endcsname{35.5}
\expandafter\def\csname pold@abl.mv100.16k.post.mbpp.min\endcsname{34.8}
\expandafter\def\csname pold@abl.mv100.16k.sft.a24\endcsname{0.0}
\expandafter\def\csname pold@abl.mv100.16k.sft.a24.sd\endcsname{0.00}
\expandafter\def\csname pold@abl.mv100.16k.sft.a25\endcsname{0.0}
\expandafter\def\csname pold@abl.mv100.16k.sft.a25.sd\endcsname{0.00}
\expandafter\def\csname pold@abl.mv100.16k.sft.amc\endcsname{0.0}
\expandafter\def\csname pold@abl.mv100.16k.sft.amc.sd\endcsname{0.00}
\expandafter\def\csname pold@abl.mv100.16k.sft.avg\endcsname{17.1}
\expandafter\def\csname pold@abl.mv100.16k.sft.avg.sd\endcsname{0.02}
\expandafter\def\csname pold@abl.mv100.16k.sft.gpqa\endcsname{24.2}
\expandafter\def\csname pold@abl.mv100.16k.sft.gpqa.sd\endcsname{0.00}
\expandafter\def\csname pold@abl.mv100.16k.sft.gsm8k\endcsname{36.6}
\expandafter\def\csname pold@abl.mv100.16k.sft.gsm8k.sd\endcsname{0.00}
\expandafter\def\csname pold@abl.mv100.16k.sft.he\endcsname{38.4}
\expandafter\def\csname pold@abl.mv100.16k.sft.he.sd\endcsname{0.00}
\expandafter\def\csname pold@abl.mv100.16k.sft.ife\endcsname{43.8}
\expandafter\def\csname pold@abl.mv100.16k.sft.ife.sd\endcsname{0.15}
\expandafter\def\csname pold@abl.mv100.16k.sft.jee\endcsname{4.1}
\expandafter\def\csname pold@abl.mv100.16k.sft.jee.sd\endcsname{0.06}
\expandafter\def\csname pold@abl.mv100.16k.sft.lcb\endcsname{0.5}
\expandafter\def\csname pold@abl.mv100.16k.sft.lcb.sd\endcsname{0.16}
\expandafter\def\csname pold@abl.mv100.16k.sft.m500\endcsname{5.3}
\expandafter\def\csname pold@abl.mv100.16k.sft.m500.sd\endcsname{0.23}
\expandafter\def\csname pold@abl.mv100.16k.sft.mbpp\endcsname{34.8}
\expandafter\def\csname pold@abl.mv100.16k.sft.mbpp.sd\endcsname{0.00}
\expandafter\def\csname pold@abl.mv100.4k.a24.max\endcsname{0.0}
\expandafter\def\csname pold@abl.mv100.4k.a24.min\endcsname{0.0}
\expandafter\def\csname pold@abl.mv100.4k.a25.max\endcsname{0.0}
\expandafter\def\csname pold@abl.mv100.4k.a25.min\endcsname{0.0}
\expandafter\def\csname pold@abl.mv100.4k.amc.max\endcsname{6.7}
\expandafter\def\csname pold@abl.mv100.4k.amc.min\endcsname{2.5}
\expandafter\def\csname pold@abl.mv100.4k.avg.max\endcsname{18.4}
\expandafter\def\csname pold@abl.mv100.4k.avg.min\endcsname{10.1}
\expandafter\def\csname pold@abl.mv100.4k.base.a24\endcsname{0.0}
\expandafter\def\csname pold@abl.mv100.4k.base.a24.sd\endcsname{0.00}
\expandafter\def\csname pold@abl.mv100.4k.base.a25\endcsname{0.0}
\expandafter\def\csname pold@abl.mv100.4k.base.a25.sd\endcsname{0.00}
\expandafter\def\csname pold@abl.mv100.4k.base.amc\endcsname{2.5}
\expandafter\def\csname pold@abl.mv100.4k.base.amc.sd\endcsname{0.00}
\expandafter\def\csname pold@abl.mv100.4k.base.avg\endcsname{10.1}
\expandafter\def\csname pold@abl.mv100.4k.base.avg.sd\endcsname{0.28}
\expandafter\def\csname pold@abl.mv100.4k.base.gpqa\endcsname{22.4}
\expandafter\def\csname pold@abl.mv100.4k.base.gpqa.sd\endcsname{2.59}
\expandafter\def\csname pold@abl.mv100.4k.base.gsm8k\endcsname{42.7}
\expandafter\def\csname pold@abl.mv100.4k.base.gsm8k.sd\endcsname{0.00}
\expandafter\def\csname pold@abl.mv100.4k.base.he\endcsname{0.0}
\expandafter\def\csname pold@abl.mv100.4k.base.he.sd\endcsname{0.00}
\expandafter\def\csname pold@abl.mv100.4k.base.ife\endcsname{26.7}
\expandafter\def\csname pold@abl.mv100.4k.base.ife.sd\endcsname{0.00}
\expandafter\def\csname pold@abl.mv100.4k.base.jee\endcsname{3.0}
\expandafter\def\csname pold@abl.mv100.4k.base.jee.sd\endcsname{0.39}
\expandafter\def\csname pold@abl.mv100.4k.base.lcb\endcsname{0.0}
\expandafter\def\csname pold@abl.mv100.4k.base.lcb.sd\endcsname{0.00}
\expandafter\def\csname pold@abl.mv100.4k.base.m500\endcsname{14.3}
\expandafter\def\csname pold@abl.mv100.4k.base.m500.sd\endcsname{0.42}
\expandafter\def\csname pold@abl.mv100.4k.base.mbpp\endcsname{0.0}
\expandafter\def\csname pold@abl.mv100.4k.base.mbpp.sd\endcsname{0.00}
\expandafter\def\csname pold@abl.mv100.4k.dpo.a24\endcsname{0.0}
\expandafter\def\csname pold@abl.mv100.4k.dpo.a24.sd\endcsname{0.00}
\expandafter\def\csname pold@abl.mv100.4k.dpo.a25\endcsname{0.0}
\expandafter\def\csname pold@abl.mv100.4k.dpo.a25.sd\endcsname{0.00}
\expandafter\def\csname pold@abl.mv100.4k.dpo.amc\endcsname{6.7}
\expandafter\def\csname pold@abl.mv100.4k.dpo.amc.sd\endcsname{1.44}
\expandafter\def\csname pold@abl.mv100.4k.dpo.avg\endcsname{18.4}
\expandafter\def\csname pold@abl.mv100.4k.dpo.avg.sd\endcsname{0.15}
\expandafter\def\csname pold@abl.mv100.4k.dpo.gpqa\endcsname{19.5}
\expandafter\def\csname pold@abl.mv100.4k.dpo.gpqa.sd\endcsname{0.29}
\expandafter\def\csname pold@abl.mv100.4k.dpo.gsm8k\endcsname{38.7}
\expandafter\def\csname pold@abl.mv100.4k.dpo.gsm8k.sd\endcsname{0.00}
\expandafter\def\csname pold@abl.mv100.4k.dpo.he\endcsname{41.5}
\expandafter\def\csname pold@abl.mv100.4k.dpo.he.sd\endcsname{0.00}
\expandafter\def\csname pold@abl.mv100.4k.dpo.ife\endcsname{43.3}
\expandafter\def\csname pold@abl.mv100.4k.dpo.ife.sd\endcsname{0.15}
\expandafter\def\csname pold@abl.mv100.4k.dpo.jee\endcsname{1.8}
\expandafter\def\csname pold@abl.mv100.4k.dpo.jee.sd\endcsname{0.17}
\expandafter\def\csname pold@abl.mv100.4k.dpo.lcb\endcsname{2.5}
\expandafter\def\csname pold@abl.mv100.4k.dpo.lcb.sd\endcsname{0.16}
\expandafter\def\csname pold@abl.mv100.4k.dpo.m500\endcsname{12.0}
\expandafter\def\csname pold@abl.mv100.4k.dpo.m500.sd\endcsname{0.53}
\expandafter\def\csname pold@abl.mv100.4k.dpo.mbpp\endcsname{36.2}
\expandafter\def\csname pold@abl.mv100.4k.dpo.mbpp.sd\endcsname{0.20}
\expandafter\def\csname pold@abl.mv100.4k.gpqa.max\endcsname{22.4}
\expandafter\def\csname pold@abl.mv100.4k.gpqa.min\endcsname{17.2}
\expandafter\def\csname pold@abl.mv100.4k.gsm8k.max\endcsname{42.7}
\expandafter\def\csname pold@abl.mv100.4k.gsm8k.min\endcsname{37.8}
\expandafter\def\csname pold@abl.mv100.4k.he.max\endcsname{41.9}
\expandafter\def\csname pold@abl.mv100.4k.he.min\endcsname{0.0}
\expandafter\def\csname pold@abl.mv100.4k.ife.max\endcsname{43.3}
\expandafter\def\csname pold@abl.mv100.4k.ife.min\endcsname{26.7}
\expandafter\def\csname pold@abl.mv100.4k.jee.max\endcsname{3.0}
\expandafter\def\csname pold@abl.mv100.4k.jee.min\endcsname{1.8}
\expandafter\def\csname pold@abl.mv100.4k.lcb.max\endcsname{2.7}
\expandafter\def\csname pold@abl.mv100.4k.lcb.min\endcsname{0.0}
\expandafter\def\csname pold@abl.mv100.4k.m500.max\endcsname{14.3}
\expandafter\def\csname pold@abl.mv100.4k.m500.min\endcsname{10.3}
\expandafter\def\csname pold@abl.mv100.4k.mbpp.max\endcsname{36.2}
\expandafter\def\csname pold@abl.mv100.4k.mbpp.min\endcsname{0.0}
\expandafter\def\csname pold@abl.mv100.4k.post.a24.max\endcsname{0.0}
\expandafter\def\csname pold@abl.mv100.4k.post.a24.min\endcsname{0.0}
\expandafter\def\csname pold@abl.mv100.4k.post.a25.max\endcsname{0.0}
\expandafter\def\csname pold@abl.mv100.4k.post.a25.min\endcsname{0.0}
\expandafter\def\csname pold@abl.mv100.4k.post.amc.max\endcsname{6.7}
\expandafter\def\csname pold@abl.mv100.4k.post.amc.min\endcsname{5.8}
\expandafter\def\csname pold@abl.mv100.4k.post.avg.max\endcsname{18.4}
\expandafter\def\csname pold@abl.mv100.4k.post.avg.min\endcsname{17.7}
\expandafter\def\csname pold@abl.mv100.4k.post.gpqa.max\endcsname{19.5}
\expandafter\def\csname pold@abl.mv100.4k.post.gpqa.min\endcsname{17.2}
\expandafter\def\csname pold@abl.mv100.4k.post.gsm8k.max\endcsname{38.7}
\expandafter\def\csname pold@abl.mv100.4k.post.gsm8k.min\endcsname{37.8}
\expandafter\def\csname pold@abl.mv100.4k.post.he.max\endcsname{41.9}
\expandafter\def\csname pold@abl.mv100.4k.post.he.min\endcsname{41.5}
\expandafter\def\csname pold@abl.mv100.4k.post.ife.max\endcsname{43.3}
\expandafter\def\csname pold@abl.mv100.4k.post.ife.min\endcsname{40.9}
\expandafter\def\csname pold@abl.mv100.4k.post.jee.max\endcsname{2.8}
\expandafter\def\csname pold@abl.mv100.4k.post.jee.min\endcsname{1.8}
\expandafter\def\csname pold@abl.mv100.4k.post.lcb.max\endcsname{2.7}
\expandafter\def\csname pold@abl.mv100.4k.post.lcb.min\endcsname{2.5}
\expandafter\def\csname pold@abl.mv100.4k.post.m500.max\endcsname{12.0}
\expandafter\def\csname pold@abl.mv100.4k.post.m500.min\endcsname{10.3}
\expandafter\def\csname pold@abl.mv100.4k.post.mbpp.max\endcsname{36.2}
\expandafter\def\csname pold@abl.mv100.4k.post.mbpp.min\endcsname{35.6}
\expandafter\def\csname pold@abl.mv100.4k.sft.a24\endcsname{0.0}
\expandafter\def\csname pold@abl.mv100.4k.sft.a24.sd\endcsname{0.00}
\expandafter\def\csname pold@abl.mv100.4k.sft.a25\endcsname{0.0}
\expandafter\def\csname pold@abl.mv100.4k.sft.a25.sd\endcsname{0.00}
\expandafter\def\csname pold@abl.mv100.4k.sft.amc\endcsname{5.8}
\expandafter\def\csname pold@abl.mv100.4k.sft.amc.sd\endcsname{1.44}
\expandafter\def\csname pold@abl.mv100.4k.sft.avg\endcsname{17.7}
\expandafter\def\csname pold@abl.mv100.4k.sft.avg.sd\endcsname{0.09}
\expandafter\def\csname pold@abl.mv100.4k.sft.gpqa\endcsname{17.2}
\expandafter\def\csname pold@abl.mv100.4k.sft.gpqa.sd\endcsname{0.51}
\expandafter\def\csname pold@abl.mv100.4k.sft.gsm8k\endcsname{37.8}
\expandafter\def\csname pold@abl.mv100.4k.sft.gsm8k.sd\endcsname{0.00}
\expandafter\def\csname pold@abl.mv100.4k.sft.he\endcsname{41.9}
\expandafter\def\csname pold@abl.mv100.4k.sft.he.sd\endcsname{0.35}
\expandafter\def\csname pold@abl.mv100.4k.sft.ife\endcsname{40.9}
\expandafter\def\csname pold@abl.mv100.4k.sft.ife.sd\endcsname{0.40}
\expandafter\def\csname pold@abl.mv100.4k.sft.jee\endcsname{2.8}
\expandafter\def\csname pold@abl.mv100.4k.sft.jee.sd\endcsname{0.49}
\expandafter\def\csname pold@abl.mv100.4k.sft.lcb\endcsname{2.7}
\expandafter\def\csname pold@abl.mv100.4k.sft.lcb.sd\endcsname{0.00}
\expandafter\def\csname pold@abl.mv100.4k.sft.m500\endcsname{10.3}
\expandafter\def\csname pold@abl.mv100.4k.sft.m500.sd\endcsname{0.23}
\expandafter\def\csname pold@abl.mv100.4k.sft.mbpp\endcsname{35.6}
\expandafter\def\csname pold@abl.mv100.4k.sft.mbpp.sd\endcsname{0.20}
\expandafter\def\csname pold@abl.mv100.a24.max\endcsname{0.0}
\expandafter\def\csname pold@abl.mv100.a24.min\endcsname{0.0}
\expandafter\def\csname pold@abl.mv100.a25.max\endcsname{0.0}
\expandafter\def\csname pold@abl.mv100.a25.min\endcsname{0.0}
\expandafter\def\csname pold@abl.mv100.amc.max\endcsname{9.2}
\expandafter\def\csname pold@abl.mv100.amc.min\endcsname{0.0}
\expandafter\def\csname pold@abl.mv100.avg.max\endcsname{21.6}
\expandafter\def\csname pold@abl.mv100.avg.min\endcsname{10.1}
\expandafter\def\csname pold@abl.mv100.gpqa.max\endcsname{24.9}
\expandafter\def\csname pold@abl.mv100.gpqa.min\endcsname{17.2}
\expandafter\def\csname pold@abl.mv100.gsm8k.max\endcsname{42.7}
\expandafter\def\csname pold@abl.mv100.gsm8k.min\endcsname{36.6}
\expandafter\def\csname pold@abl.mv100.he.max\endcsname{41.9}
\expandafter\def\csname pold@abl.mv100.he.min\endcsname{0.0}
\expandafter\def\csname pold@abl.mv100.ife.max\endcsname{45.0}
\expandafter\def\csname pold@abl.mv100.ife.min\endcsname{26.7}
\expandafter\def\csname pold@abl.mv100.jee.max\endcsname{8.6}
\expandafter\def\csname pold@abl.mv100.jee.min\endcsname{1.8}
\expandafter\def\csname pold@abl.mv100.lcb.max\endcsname{3.8}
\expandafter\def\csname pold@abl.mv100.lcb.min\endcsname{0.0}
\expandafter\def\csname pold@abl.mv100.m500.max\endcsname{33.9}
\expandafter\def\csname pold@abl.mv100.m500.min\endcsname{5.2}
\expandafter\def\csname pold@abl.mv100.mbpp.max\endcsname{36.2}
\expandafter\def\csname pold@abl.mv100.mbpp.min\endcsname{0.0}
\expandafter\def\csname pold@abl.mv100.post.a24.max\endcsname{0.0}
\expandafter\def\csname pold@abl.mv100.post.a24.min\endcsname{0.0}
\expandafter\def\csname pold@abl.mv100.post.a25.max\endcsname{0.0}
\expandafter\def\csname pold@abl.mv100.post.a25.min\endcsname{0.0}
\expandafter\def\csname pold@abl.mv100.post.amc.max\endcsname{6.7}
\expandafter\def\csname pold@abl.mv100.post.amc.min\endcsname{0.0}
\expandafter\def\csname pold@abl.mv100.post.avg.max\endcsname{18.4}
\expandafter\def\csname pold@abl.mv100.post.avg.min\endcsname{17.1}
\expandafter\def\csname pold@abl.mv100.post.gpqa.max\endcsname{24.2}
\expandafter\def\csname pold@abl.mv100.post.gpqa.min\endcsname{17.2}
\expandafter\def\csname pold@abl.mv100.post.gsm8k.max\endcsname{38.7}
\expandafter\def\csname pold@abl.mv100.post.gsm8k.min\endcsname{36.6}
\expandafter\def\csname pold@abl.mv100.post.he.max\endcsname{41.9}
\expandafter\def\csname pold@abl.mv100.post.he.min\endcsname{38.4}
\expandafter\def\csname pold@abl.mv100.post.ife.max\endcsname{45.0}
\expandafter\def\csname pold@abl.mv100.post.ife.min\endcsname{40.9}
\expandafter\def\csname pold@abl.mv100.post.jee.max\endcsname{4.1}
\expandafter\def\csname pold@abl.mv100.post.jee.min\endcsname{1.8}
\expandafter\def\csname pold@abl.mv100.post.lcb.max\endcsname{2.7}
\expandafter\def\csname pold@abl.mv100.post.lcb.min\endcsname{0.4}
\expandafter\def\csname pold@abl.mv100.post.m500.max\endcsname{12.0}
\expandafter\def\csname pold@abl.mv100.post.m500.min\endcsname{5.2}
\expandafter\def\csname pold@abl.mv100.post.mbpp.max\endcsname{36.2}
\expandafter\def\csname pold@abl.mv100.post.mbpp.min\endcsname{34.8}
\expandafter\def\csname pold@abl.noinst.16k.a24.max\endcsname{0.0}
\expandafter\def\csname pold@abl.noinst.16k.a24.min\endcsname{0.0}
\expandafter\def\csname pold@abl.noinst.16k.a25.max\endcsname{0.0}
\expandafter\def\csname pold@abl.noinst.16k.a25.min\endcsname{0.0}
\expandafter\def\csname pold@abl.noinst.16k.amc.max\endcsname{0.0}
\expandafter\def\csname pold@abl.noinst.16k.amc.min\endcsname{0.0}
\expandafter\def\csname pold@abl.noinst.16k.avg.max\endcsname{9.8}
\expandafter\def\csname pold@abl.noinst.16k.avg.min\endcsname{8.8}
\expandafter\def\csname pold@abl.noinst.16k.base.a24\endcsname{0.0}
\expandafter\def\csname pold@abl.noinst.16k.base.a24.sd\endcsname{0.00}
\expandafter\def\csname pold@abl.noinst.16k.base.a25\endcsname{0.0}
\expandafter\def\csname pold@abl.noinst.16k.base.a25.sd\endcsname{0.00}
\expandafter\def\csname pold@abl.noinst.16k.base.amc\endcsname{0.0}
\expandafter\def\csname pold@abl.noinst.16k.base.amc.sd\endcsname{0.00}
\expandafter\def\csname pold@abl.noinst.16k.base.avg\endcsname{8.8}
\expandafter\def\csname pold@abl.noinst.16k.base.avg.sd\endcsname{0.07}
\expandafter\def\csname pold@abl.noinst.16k.base.gpqa\endcsname{25.4}
\expandafter\def\csname pold@abl.noinst.16k.base.gpqa.sd\endcsname{0.29}
\expandafter\def\csname pold@abl.noinst.16k.base.gsm8k\endcsname{4.2}
\expandafter\def\csname pold@abl.noinst.16k.base.gsm8k.sd\endcsname{0.00}
\expandafter\def\csname pold@abl.noinst.16k.base.he\endcsname{10.4}
\expandafter\def\csname pold@abl.noinst.16k.base.he.sd\endcsname{0.00}
\expandafter\def\csname pold@abl.noinst.16k.base.ife\endcsname{37.0}
\expandafter\def\csname pold@abl.noinst.16k.base.ife.sd\endcsname{0.20}
\expandafter\def\csname pold@abl.noinst.16k.base.jee\endcsname{5.0}
\expandafter\def\csname pold@abl.noinst.16k.base.jee.sd\endcsname{0.26}
\expandafter\def\csname pold@abl.noinst.16k.base.lcb\endcsname{0.0}
\expandafter\def\csname pold@abl.noinst.16k.base.lcb.sd\endcsname{0.00}
\expandafter\def\csname pold@abl.noinst.16k.base.m500\endcsname{1.9}
\expandafter\def\csname pold@abl.noinst.16k.base.m500.sd\endcsname{0.31}
\expandafter\def\csname pold@abl.noinst.16k.base.mbpp\endcsname{12.3}
\expandafter\def\csname pold@abl.noinst.16k.base.mbpp.sd\endcsname{0.12}
\expandafter\def\csname pold@abl.noinst.16k.dpo.a24\endcsname{0.0}
\expandafter\def\csname pold@abl.noinst.16k.dpo.a24.sd\endcsname{0.00}
\expandafter\def\csname pold@abl.noinst.16k.dpo.a25\endcsname{0.0}
\expandafter\def\csname pold@abl.noinst.16k.dpo.a25.sd\endcsname{0.00}
\expandafter\def\csname pold@abl.noinst.16k.dpo.amc\endcsname{0.0}
\expandafter\def\csname pold@abl.noinst.16k.dpo.amc.sd\endcsname{0.00}
\expandafter\def\csname pold@abl.noinst.16k.dpo.avg\endcsname{9.8}
\expandafter\def\csname pold@abl.noinst.16k.dpo.avg.sd\endcsname{0.10}
\expandafter\def\csname pold@abl.noinst.16k.dpo.gpqa\endcsname{26.3}
\expandafter\def\csname pold@abl.noinst.16k.dpo.gpqa.sd\endcsname{0.00}
\expandafter\def\csname pold@abl.noinst.16k.dpo.gsm8k\endcsname{4.8}
\expandafter\def\csname pold@abl.noinst.16k.dpo.gsm8k.sd\endcsname{0.00}
\expandafter\def\csname pold@abl.noinst.16k.dpo.he\endcsname{14.4}
\expandafter\def\csname pold@abl.noinst.16k.dpo.he.sd\endcsname{0.70}
\expandafter\def\csname pold@abl.noinst.16k.dpo.ife\endcsname{41.9}
\expandafter\def\csname pold@abl.noinst.16k.dpo.ife.sd\endcsname{0.13}
\expandafter\def\csname pold@abl.noinst.16k.dpo.jee\endcsname{2.0}
\expandafter\def\csname pold@abl.noinst.16k.dpo.jee.sd\endcsname{0.25}
\expandafter\def\csname pold@abl.noinst.16k.dpo.lcb\endcsname{0.0}
\expandafter\def\csname pold@abl.noinst.16k.dpo.lcb.sd\endcsname{0.00}
\expandafter\def\csname pold@abl.noinst.16k.dpo.m500\endcsname{2.4}
\expandafter\def\csname pold@abl.noinst.16k.dpo.m500.sd\endcsname{0.35}
\expandafter\def\csname pold@abl.noinst.16k.dpo.mbpp\endcsname{15.5}
\expandafter\def\csname pold@abl.noinst.16k.dpo.mbpp.sd\endcsname{0.12}
\expandafter\def\csname pold@abl.noinst.16k.gpqa.max\endcsname{26.3}
\expandafter\def\csname pold@abl.noinst.16k.gpqa.min\endcsname{25.4}
\expandafter\def\csname pold@abl.noinst.16k.gsm8k.max\endcsname{4.8}
\expandafter\def\csname pold@abl.noinst.16k.gsm8k.min\endcsname{4.2}
\expandafter\def\csname pold@abl.noinst.16k.he.max\endcsname{15.0}
\expandafter\def\csname pold@abl.noinst.16k.he.min\endcsname{10.4}
\expandafter\def\csname pold@abl.noinst.16k.ife.max\endcsname{41.9}
\expandafter\def\csname pold@abl.noinst.16k.ife.min\endcsname{37.0}
\expandafter\def\csname pold@abl.noinst.16k.jee.max\endcsname{5.0}
\expandafter\def\csname pold@abl.noinst.16k.jee.min\endcsname{2.0}
\expandafter\def\csname pold@abl.noinst.16k.lcb.max\endcsname{0.2}
\expandafter\def\csname pold@abl.noinst.16k.lcb.min\endcsname{0.0}
\expandafter\def\csname pold@abl.noinst.16k.m500.max\endcsname{2.4}
\expandafter\def\csname pold@abl.noinst.16k.m500.min\endcsname{1.8}
\expandafter\def\csname pold@abl.noinst.16k.mbpp.max\endcsname{15.9}
\expandafter\def\csname pold@abl.noinst.16k.mbpp.min\endcsname{12.3}
\expandafter\def\csname pold@abl.noinst.16k.post.a24.max\endcsname{0.0}
\expandafter\def\csname pold@abl.noinst.16k.post.a24.min\endcsname{0.0}
\expandafter\def\csname pold@abl.noinst.16k.post.a25.max\endcsname{0.0}
\expandafter\def\csname pold@abl.noinst.16k.post.a25.min\endcsname{0.0}
\expandafter\def\csname pold@abl.noinst.16k.post.amc.max\endcsname{0.0}
\expandafter\def\csname pold@abl.noinst.16k.post.amc.min\endcsname{0.0}
\expandafter\def\csname pold@abl.noinst.16k.post.avg.max\endcsname{9.8}
\expandafter\def\csname pold@abl.noinst.16k.post.avg.min\endcsname{9.6}
\expandafter\def\csname pold@abl.noinst.16k.post.gpqa.max\endcsname{26.3}
\expandafter\def\csname pold@abl.noinst.16k.post.gpqa.min\endcsname{25.9}
\expandafter\def\csname pold@abl.noinst.16k.post.gsm8k.max\endcsname{4.8}
\expandafter\def\csname pold@abl.noinst.16k.post.gsm8k.min\endcsname{4.5}
\expandafter\def\csname pold@abl.noinst.16k.post.he.max\endcsname{15.0}
\expandafter\def\csname pold@abl.noinst.16k.post.he.min\endcsname{14.4}
\expandafter\def\csname pold@abl.noinst.16k.post.ife.max\endcsname{41.9}
\expandafter\def\csname pold@abl.noinst.16k.post.ife.min\endcsname{40.4}
\expandafter\def\csname pold@abl.noinst.16k.post.jee.max\endcsname{2.1}
\expandafter\def\csname pold@abl.noinst.16k.post.jee.min\endcsname{2.0}
\expandafter\def\csname pold@abl.noinst.16k.post.lcb.max\endcsname{0.2}
\expandafter\def\csname pold@abl.noinst.16k.post.lcb.min\endcsname{0.0}
\expandafter\def\csname pold@abl.noinst.16k.post.m500.max\endcsname{2.4}
\expandafter\def\csname pold@abl.noinst.16k.post.m500.min\endcsname{1.8}
\expandafter\def\csname pold@abl.noinst.16k.post.mbpp.max\endcsname{15.9}
\expandafter\def\csname pold@abl.noinst.16k.post.mbpp.min\endcsname{15.5}
\expandafter\def\csname pold@abl.noinst.16k.sft.a24\endcsname{0.0}
\expandafter\def\csname pold@abl.noinst.16k.sft.a24.sd\endcsname{0.00}
\expandafter\def\csname pold@abl.noinst.16k.sft.a25\endcsname{0.0}
\expandafter\def\csname pold@abl.noinst.16k.sft.a25.sd\endcsname{0.00}
\expandafter\def\csname pold@abl.noinst.16k.sft.amc\endcsname{0.0}
\expandafter\def\csname pold@abl.noinst.16k.sft.amc.sd\endcsname{0.00}
\expandafter\def\csname pold@abl.noinst.16k.sft.avg\endcsname{9.6}
\expandafter\def\csname pold@abl.noinst.16k.sft.avg.sd\endcsname{0.09}
\expandafter\def\csname pold@abl.noinst.16k.sft.gpqa\endcsname{25.9}
\expandafter\def\csname pold@abl.noinst.16k.sft.gpqa.sd\endcsname{0.77}
\expandafter\def\csname pold@abl.noinst.16k.sft.gsm8k\endcsname{4.5}
\expandafter\def\csname pold@abl.noinst.16k.sft.gsm8k.sd\endcsname{0.00}
\expandafter\def\csname pold@abl.noinst.16k.sft.he\endcsname{15.0}
\expandafter\def\csname pold@abl.noinst.16k.sft.he.sd\endcsname{0.35}
\expandafter\def\csname pold@abl.noinst.16k.sft.ife\endcsname{40.4}
\expandafter\def\csname pold@abl.noinst.16k.sft.ife.sd\endcsname{0.08}
\expandafter\def\csname pold@abl.noinst.16k.sft.jee\endcsname{2.1}
\expandafter\def\csname pold@abl.noinst.16k.sft.jee.sd\endcsname{0.15}
\expandafter\def\csname pold@abl.noinst.16k.sft.lcb\endcsname{0.2}
\expandafter\def\csname pold@abl.noinst.16k.sft.lcb.sd\endcsname{0.16}
\expandafter\def\csname pold@abl.noinst.16k.sft.m500\endcsname{1.8}
\expandafter\def\csname pold@abl.noinst.16k.sft.m500.sd\endcsname{0.20}
\expandafter\def\csname pold@abl.noinst.16k.sft.mbpp\endcsname{15.9}
\expandafter\def\csname pold@abl.noinst.16k.sft.mbpp.sd\endcsname{0.12}
\expandafter\def\csname pold@abl.noinst.4k.a24.max\endcsname{0.0}
\expandafter\def\csname pold@abl.noinst.4k.a24.min\endcsname{0.0}
\expandafter\def\csname pold@abl.noinst.4k.a25.max\endcsname{0.0}
\expandafter\def\csname pold@abl.noinst.4k.a25.min\endcsname{0.0}
\expandafter\def\csname pold@abl.noinst.4k.amc.max\endcsname{4.2}
\expandafter\def\csname pold@abl.noinst.4k.amc.min\endcsname{0.0}
\expandafter\def\csname pold@abl.noinst.4k.avg.max\endcsname{9.3}
\expandafter\def\csname pold@abl.noinst.4k.avg.min\endcsname{6.4}
\expandafter\def\csname pold@abl.noinst.4k.base.a24\endcsname{0.0}
\expandafter\def\csname pold@abl.noinst.4k.base.a24.sd\endcsname{0.00}
\expandafter\def\csname pold@abl.noinst.4k.base.a25\endcsname{0.0}
\expandafter\def\csname pold@abl.noinst.4k.base.a25.sd\endcsname{0.00}
\expandafter\def\csname pold@abl.noinst.4k.base.amc\endcsname{0.0}
\expandafter\def\csname pold@abl.noinst.4k.base.amc.sd\endcsname{0.00}
\expandafter\def\csname pold@abl.noinst.4k.base.avg\endcsname{6.4}
\expandafter\def\csname pold@abl.noinst.4k.base.avg.sd\endcsname{0.02}
\expandafter\def\csname pold@abl.noinst.4k.base.gpqa\endcsname{23.1}
\expandafter\def\csname pold@abl.noinst.4k.base.gpqa.sd\endcsname{0.29}
\expandafter\def\csname pold@abl.noinst.4k.base.gsm8k\endcsname{2.1}
\expandafter\def\csname pold@abl.noinst.4k.base.gsm8k.sd\endcsname{0.00}
\expandafter\def\csname pold@abl.noinst.4k.base.he\endcsname{0.0}
\expandafter\def\csname pold@abl.noinst.4k.base.he.sd\endcsname{0.00}
\expandafter\def\csname pold@abl.noinst.4k.base.ife\endcsname{30.8}
\expandafter\def\csname pold@abl.noinst.4k.base.ife.sd\endcsname{0.00}
\expandafter\def\csname pold@abl.noinst.4k.base.jee\endcsname{0.0}
\expandafter\def\csname pold@abl.noinst.4k.base.jee.sd\endcsname{0.00}
\expandafter\def\csname pold@abl.noinst.4k.base.lcb\endcsname{0.0}
\expandafter\def\csname pold@abl.noinst.4k.base.lcb.sd\endcsname{0.00}
\expandafter\def\csname pold@abl.noinst.4k.base.m500\endcsname{0.4}
\expandafter\def\csname pold@abl.noinst.4k.base.m500.sd\endcsname{0.00}
\expandafter\def\csname pold@abl.noinst.4k.base.mbpp\endcsname{14.5}
\expandafter\def\csname pold@abl.noinst.4k.base.mbpp.sd\endcsname{0.23}
\expandafter\def\csname pold@abl.noinst.4k.dpo.a24\endcsname{0.0}
\expandafter\def\csname pold@abl.noinst.4k.dpo.a24.sd\endcsname{0.00}
\expandafter\def\csname pold@abl.noinst.4k.dpo.a25\endcsname{0.0}
\expandafter\def\csname pold@abl.noinst.4k.dpo.a25.sd\endcsname{0.00}
\expandafter\def\csname pold@abl.noinst.4k.dpo.amc\endcsname{4.2}
\expandafter\def\csname pold@abl.noinst.4k.dpo.amc.sd\endcsname{1.44}
\expandafter\def\csname pold@abl.noinst.4k.dpo.avg\endcsname{9.3}
\expandafter\def\csname pold@abl.noinst.4k.dpo.avg.sd\endcsname{0.05}
\expandafter\def\csname pold@abl.noinst.4k.dpo.gpqa\endcsname{22.4}
\expandafter\def\csname pold@abl.noinst.4k.dpo.gpqa.sd\endcsname{0.29}
\expandafter\def\csname pold@abl.noinst.4k.dpo.gsm8k\endcsname{4.0}
\expandafter\def\csname pold@abl.noinst.4k.dpo.gsm8k.sd\endcsname{0.00}
\expandafter\def\csname pold@abl.noinst.4k.dpo.he\endcsname{14.0}
\expandafter\def\csname pold@abl.noinst.4k.dpo.he.sd\endcsname{0.00}
\expandafter\def\csname pold@abl.noinst.4k.dpo.ife\endcsname{36.7}
\expandafter\def\csname pold@abl.noinst.4k.dpo.ife.sd\endcsname{0.39}
\expandafter\def\csname pold@abl.noinst.4k.dpo.jee\endcsname{3.9}
\expandafter\def\csname pold@abl.noinst.4k.dpo.jee.sd\endcsname{0.34}
\expandafter\def\csname pold@abl.noinst.4k.dpo.lcb\endcsname{0.1}
\expandafter\def\csname pold@abl.noinst.4k.dpo.lcb.sd\endcsname{0.16}
\expandafter\def\csname pold@abl.noinst.4k.dpo.m500\endcsname{2.6}
\expandafter\def\csname pold@abl.noinst.4k.dpo.m500.sd\endcsname{0.35}
\expandafter\def\csname pold@abl.noinst.4k.dpo.mbpp\endcsname{14.3}
\expandafter\def\csname pold@abl.noinst.4k.dpo.mbpp.sd\endcsname{0.12}
\expandafter\def\csname pold@abl.noinst.4k.gpqa.max\endcsname{23.1}
\expandafter\def\csname pold@abl.noinst.4k.gpqa.min\endcsname{22.4}
\expandafter\def\csname pold@abl.noinst.4k.gsm8k.max\endcsname{4.0}
\expandafter\def\csname pold@abl.noinst.4k.gsm8k.min\endcsname{2.1}
\expandafter\def\csname pold@abl.noinst.4k.he.max\endcsname{14.0}
\expandafter\def\csname pold@abl.noinst.4k.he.min\endcsname{0.0}
\expandafter\def\csname pold@abl.noinst.4k.ife.max\endcsname{36.7}
\expandafter\def\csname pold@abl.noinst.4k.ife.min\endcsname{30.8}
\expandafter\def\csname pold@abl.noinst.4k.jee.max\endcsname{3.9}
\expandafter\def\csname pold@abl.noinst.4k.jee.min\endcsname{0.0}
\expandafter\def\csname pold@abl.noinst.4k.lcb.max\endcsname{0.5}
\expandafter\def\csname pold@abl.noinst.4k.lcb.min\endcsname{0.0}
\expandafter\def\csname pold@abl.noinst.4k.m500.max\endcsname{2.6}
\expandafter\def\csname pold@abl.noinst.4k.m500.min\endcsname{0.4}
\expandafter\def\csname pold@abl.noinst.4k.mbpp.max\endcsname{14.9}
\expandafter\def\csname pold@abl.noinst.4k.mbpp.min\endcsname{14.3}
\expandafter\def\csname pold@abl.noinst.4k.post.a24.max\endcsname{0.0}
\expandafter\def\csname pold@abl.noinst.4k.post.a24.min\endcsname{0.0}
\expandafter\def\csname pold@abl.noinst.4k.post.a25.max\endcsname{0.0}
\expandafter\def\csname pold@abl.noinst.4k.post.a25.min\endcsname{0.0}
\expandafter\def\csname pold@abl.noinst.4k.post.amc.max\endcsname{4.2}
\expandafter\def\csname pold@abl.noinst.4k.post.amc.min\endcsname{0.8}
\expandafter\def\csname pold@abl.noinst.4k.post.avg.max\endcsname{9.3}
\expandafter\def\csname pold@abl.noinst.4k.post.avg.min\endcsname{8.7}
\expandafter\def\csname pold@abl.noinst.4k.post.gpqa.max\endcsname{23.1}
\expandafter\def\csname pold@abl.noinst.4k.post.gpqa.min\endcsname{22.4}
\expandafter\def\csname pold@abl.noinst.4k.post.gsm8k.max\endcsname{4.0}
\expandafter\def\csname pold@abl.noinst.4k.post.gsm8k.min\endcsname{3.9}
\expandafter\def\csname pold@abl.noinst.4k.post.he.max\endcsname{14.0}
\expandafter\def\csname pold@abl.noinst.4k.post.he.min\endcsname{12.8}
\expandafter\def\csname pold@abl.noinst.4k.post.ife.max\endcsname{36.7}
\expandafter\def\csname pold@abl.noinst.4k.post.ife.min\endcsname{35.0}
\expandafter\def\csname pold@abl.noinst.4k.post.jee.max\endcsname{3.9}
\expandafter\def\csname pold@abl.noinst.4k.post.jee.min\endcsname{2.5}
\expandafter\def\csname pold@abl.noinst.4k.post.lcb.max\endcsname{0.5}
\expandafter\def\csname pold@abl.noinst.4k.post.lcb.min\endcsname{0.1}
\expandafter\def\csname pold@abl.noinst.4k.post.m500.max\endcsname{2.6}
\expandafter\def\csname pold@abl.noinst.4k.post.m500.min\endcsname{2.3}
\expandafter\def\csname pold@abl.noinst.4k.post.mbpp.max\endcsname{14.9}
\expandafter\def\csname pold@abl.noinst.4k.post.mbpp.min\endcsname{14.3}
\expandafter\def\csname pold@abl.noinst.4k.sft.a24\endcsname{0.0}
\expandafter\def\csname pold@abl.noinst.4k.sft.a24.sd\endcsname{0.00}
\expandafter\def\csname pold@abl.noinst.4k.sft.a25\endcsname{0.0}
\expandafter\def\csname pold@abl.noinst.4k.sft.a25.sd\endcsname{0.00}
\expandafter\def\csname pold@abl.noinst.4k.sft.amc\endcsname{0.8}
\expandafter\def\csname pold@abl.noinst.4k.sft.amc.sd\endcsname{1.44}
\expandafter\def\csname pold@abl.noinst.4k.sft.avg\endcsname{8.7}
\expandafter\def\csname pold@abl.noinst.4k.sft.avg.sd\endcsname{0.21}
\expandafter\def\csname pold@abl.noinst.4k.sft.gpqa\endcsname{23.1}
\expandafter\def\csname pold@abl.noinst.4k.sft.gpqa.sd\endcsname{0.29}
\expandafter\def\csname pold@abl.noinst.4k.sft.gsm8k\endcsname{3.9}
\expandafter\def\csname pold@abl.noinst.4k.sft.gsm8k.sd\endcsname{0.00}
\expandafter\def\csname pold@abl.noinst.4k.sft.he\endcsname{12.8}
\expandafter\def\csname pold@abl.noinst.4k.sft.he.sd\endcsname{0.00}
\expandafter\def\csname pold@abl.noinst.4k.sft.ife\endcsname{35.0}
\expandafter\def\csname pold@abl.noinst.4k.sft.ife.sd\endcsname{0.30}
\expandafter\def\csname pold@abl.noinst.4k.sft.jee\endcsname{2.5}
\expandafter\def\csname pold@abl.noinst.4k.sft.jee.sd\endcsname{0.10}
\expandafter\def\csname pold@abl.noinst.4k.sft.lcb\endcsname{0.5}
\expandafter\def\csname pold@abl.noinst.4k.sft.lcb.sd\endcsname{0.00}
\expandafter\def\csname pold@abl.noinst.4k.sft.m500\endcsname{2.3}
\expandafter\def\csname pold@abl.noinst.4k.sft.m500.sd\endcsname{0.12}
\expandafter\def\csname pold@abl.noinst.4k.sft.mbpp\endcsname{14.9}
\expandafter\def\csname pold@abl.noinst.4k.sft.mbpp.sd\endcsname{0.23}
\expandafter\def\csname pold@abl.noinst.a24.max\endcsname{0.0}
\expandafter\def\csname pold@abl.noinst.a24.min\endcsname{0.0}
\expandafter\def\csname pold@abl.noinst.a25.max\endcsname{0.0}
\expandafter\def\csname pold@abl.noinst.a25.min\endcsname{0.0}
\expandafter\def\csname pold@abl.noinst.amc.max\endcsname{4.2}
\expandafter\def\csname pold@abl.noinst.amc.min\endcsname{0.0}
\expandafter\def\csname pold@abl.noinst.avg.max\endcsname{9.8}
\expandafter\def\csname pold@abl.noinst.avg.min\endcsname{6.4}
\expandafter\def\csname pold@abl.noinst.gpqa.max\endcsname{26.3}
\expandafter\def\csname pold@abl.noinst.gpqa.min\endcsname{22.4}
\expandafter\def\csname pold@abl.noinst.gsm8k.max\endcsname{4.8}
\expandafter\def\csname pold@abl.noinst.gsm8k.min\endcsname{2.1}
\expandafter\def\csname pold@abl.noinst.he.max\endcsname{15.0}
\expandafter\def\csname pold@abl.noinst.he.min\endcsname{0.0}
\expandafter\def\csname pold@abl.noinst.ife.max\endcsname{41.9}
\expandafter\def\csname pold@abl.noinst.ife.min\endcsname{30.8}
\expandafter\def\csname pold@abl.noinst.jee.max\endcsname{5.0}
\expandafter\def\csname pold@abl.noinst.jee.min\endcsname{0.0}
\expandafter\def\csname pold@abl.noinst.lcb.max\endcsname{0.5}
\expandafter\def\csname pold@abl.noinst.lcb.min\endcsname{0.0}
\expandafter\def\csname pold@abl.noinst.m500.max\endcsname{2.6}
\expandafter\def\csname pold@abl.noinst.m500.min\endcsname{0.4}
\expandafter\def\csname pold@abl.noinst.mbpp.max\endcsname{15.9}
\expandafter\def\csname pold@abl.noinst.mbpp.min\endcsname{12.3}
\expandafter\def\csname pold@abl.noinst.post.a24.max\endcsname{0.0}
\expandafter\def\csname pold@abl.noinst.post.a24.min\endcsname{0.0}
\expandafter\def\csname pold@abl.noinst.post.a25.max\endcsname{0.0}
\expandafter\def\csname pold@abl.noinst.post.a25.min\endcsname{0.0}
\expandafter\def\csname pold@abl.noinst.post.amc.max\endcsname{4.2}
\expandafter\def\csname pold@abl.noinst.post.amc.min\endcsname{0.0}
\expandafter\def\csname pold@abl.noinst.post.avg.max\endcsname{9.8}
\expandafter\def\csname pold@abl.noinst.post.avg.min\endcsname{8.7}
\expandafter\def\csname pold@abl.noinst.post.gpqa.max\endcsname{26.3}
\expandafter\def\csname pold@abl.noinst.post.gpqa.min\endcsname{22.4}
\expandafter\def\csname pold@abl.noinst.post.gsm8k.max\endcsname{4.8}
\expandafter\def\csname pold@abl.noinst.post.gsm8k.min\endcsname{3.9}
\expandafter\def\csname pold@abl.noinst.post.he.max\endcsname{15.0}
\expandafter\def\csname pold@abl.noinst.post.he.min\endcsname{12.8}
\expandafter\def\csname pold@abl.noinst.post.ife.max\endcsname{41.9}
\expandafter\def\csname pold@abl.noinst.post.ife.min\endcsname{35.0}
\expandafter\def\csname pold@abl.noinst.post.jee.max\endcsname{3.9}
\expandafter\def\csname pold@abl.noinst.post.jee.min\endcsname{2.0}
\expandafter\def\csname pold@abl.noinst.post.lcb.max\endcsname{0.5}
\expandafter\def\csname pold@abl.noinst.post.lcb.min\endcsname{0.0}
\expandafter\def\csname pold@abl.noinst.post.m500.max\endcsname{2.6}
\expandafter\def\csname pold@abl.noinst.post.m500.min\endcsname{1.8}
\expandafter\def\csname pold@abl.noinst.post.mbpp.max\endcsname{15.9}
\expandafter\def\csname pold@abl.noinst.post.mbpp.min\endcsname{14.3}
\expandafter\def\csname pold@abl.noweb.16k.a24.max\endcsname{5.6}
\expandafter\def\csname pold@abl.noweb.16k.a24.min\endcsname{0.0}
\expandafter\def\csname pold@abl.noweb.16k.a25.max\endcsname{3.3}
\expandafter\def\csname pold@abl.noweb.16k.a25.min\endcsname{0.0}
\expandafter\def\csname pold@abl.noweb.16k.amc.max\endcsname{10.0}
\expandafter\def\csname pold@abl.noweb.16k.amc.min\endcsname{7.5}
\expandafter\def\csname pold@abl.noweb.16k.avg.max\endcsname{21.7}
\expandafter\def\csname pold@abl.noweb.16k.avg.min\endcsname{19.6}
\expandafter\def\csname pold@abl.noweb.16k.base.a24\endcsname{0.0}
\expandafter\def\csname pold@abl.noweb.16k.base.a24.sd\endcsname{0.00}
\expandafter\def\csname pold@abl.noweb.16k.base.a25\endcsname{3.3}
\expandafter\def\csname pold@abl.noweb.16k.base.a25.sd\endcsname{0.00}
\expandafter\def\csname pold@abl.noweb.16k.base.amc\endcsname{10.0}
\expandafter\def\csname pold@abl.noweb.16k.base.amc.sd\endcsname{0.00}
\expandafter\def\csname pold@abl.noweb.16k.base.avg\endcsname{21.7}
\expandafter\def\csname pold@abl.noweb.16k.base.avg.sd\endcsname{0.09}
\expandafter\def\csname pold@abl.noweb.16k.base.gpqa\endcsname{21.7}
\expandafter\def\csname pold@abl.noweb.16k.base.gpqa.sd\endcsname{0.00}
\expandafter\def\csname pold@abl.noweb.16k.base.gsm8k\endcsname{44.6}
\expandafter\def\csname pold@abl.noweb.16k.base.gsm8k.sd\endcsname{0.00}
\expandafter\def\csname pold@abl.noweb.16k.base.he\endcsname{39.0}
\expandafter\def\csname pold@abl.noweb.16k.base.he.sd\endcsname{0.00}
\expandafter\def\csname pold@abl.noweb.16k.base.ife\endcsname{41.4}
\expandafter\def\csname pold@abl.noweb.16k.base.ife.sd\endcsname{0.27}
\expandafter\def\csname pold@abl.noweb.16k.base.jee\endcsname{6.0}
\expandafter\def\csname pold@abl.noweb.16k.base.jee.sd\endcsname{0.46}
\expandafter\def\csname pold@abl.noweb.16k.base.lcb\endcsname{2.1}
\expandafter\def\csname pold@abl.noweb.16k.base.lcb.sd\endcsname{0.41}
\expandafter\def\csname pold@abl.noweb.16k.base.m500\endcsname{34.0}
\expandafter\def\csname pold@abl.noweb.16k.base.m500.sd\endcsname{0.69}
\expandafter\def\csname pold@abl.noweb.16k.base.mbpp\endcsname{36.4}
\expandafter\def\csname pold@abl.noweb.16k.base.mbpp.sd\endcsname{0.00}
\expandafter\def\csname pold@abl.noweb.16k.dpo.a24\endcsname{5.6}
\expandafter\def\csname pold@abl.noweb.16k.dpo.a24.sd\endcsname{1.92}
\expandafter\def\csname pold@abl.noweb.16k.dpo.a25\endcsname{0.0}
\expandafter\def\csname pold@abl.noweb.16k.dpo.a25.sd\endcsname{0.00}
\expandafter\def\csname pold@abl.noweb.16k.dpo.amc\endcsname{10.0}
\expandafter\def\csname pold@abl.noweb.16k.dpo.amc.sd\endcsname{0.00}
\expandafter\def\csname pold@abl.noweb.16k.dpo.avg\endcsname{20.1}
\expandafter\def\csname pold@abl.noweb.16k.dpo.avg.sd\endcsname{0.18}
\expandafter\def\csname pold@abl.noweb.16k.dpo.gpqa\endcsname{23.2}
\expandafter\def\csname pold@abl.noweb.16k.dpo.gpqa.sd\endcsname{0.00}
\expandafter\def\csname pold@abl.noweb.16k.dpo.gsm8k\endcsname{34.3}
\expandafter\def\csname pold@abl.noweb.16k.dpo.gsm8k.sd\endcsname{0.00}
\expandafter\def\csname pold@abl.noweb.16k.dpo.he\endcsname{39.8}
\expandafter\def\csname pold@abl.noweb.16k.dpo.he.sd\endcsname{0.35}
\expandafter\def\csname pold@abl.noweb.16k.dpo.ife\endcsname{43.8}
\expandafter\def\csname pold@abl.noweb.16k.dpo.ife.sd\endcsname{0.91}
\expandafter\def\csname pold@abl.noweb.16k.dpo.jee\endcsname{3.7}
\expandafter\def\csname pold@abl.noweb.16k.dpo.jee.sd\endcsname{0.07}
\expandafter\def\csname pold@abl.noweb.16k.dpo.lcb\endcsname{1.6}
\expandafter\def\csname pold@abl.noweb.16k.dpo.lcb.sd\endcsname{0.27}
\expandafter\def\csname pold@abl.noweb.16k.dpo.m500\endcsname{22.9}
\expandafter\def\csname pold@abl.noweb.16k.dpo.m500.sd\endcsname{1.17}
\expandafter\def\csname pold@abl.noweb.16k.dpo.mbpp\endcsname{35.7}
\expandafter\def\csname pold@abl.noweb.16k.dpo.mbpp.sd\endcsname{0.12}
\expandafter\def\csname pold@abl.noweb.16k.gpqa.max\endcsname{23.2}
\expandafter\def\csname pold@abl.noweb.16k.gpqa.min\endcsname{21.7}
\expandafter\def\csname pold@abl.noweb.16k.gsm8k.max\endcsname{44.6}
\expandafter\def\csname pold@abl.noweb.16k.gsm8k.min\endcsname{33.4}
\expandafter\def\csname pold@abl.noweb.16k.he.max\endcsname{41.3}
\expandafter\def\csname pold@abl.noweb.16k.he.min\endcsname{39.0}
\expandafter\def\csname pold@abl.noweb.16k.ife.max\endcsname{43.8}
\expandafter\def\csname pold@abl.noweb.16k.ife.min\endcsname{41.4}
\expandafter\def\csname pold@abl.noweb.16k.jee.max\endcsname{6.0}
\expandafter\def\csname pold@abl.noweb.16k.jee.min\endcsname{3.6}
\expandafter\def\csname pold@abl.noweb.16k.lcb.max\endcsname{2.1}
\expandafter\def\csname pold@abl.noweb.16k.lcb.min\endcsname{1.6}
\expandafter\def\csname pold@abl.noweb.16k.m500.max\endcsname{34.0}
\expandafter\def\csname pold@abl.noweb.16k.m500.min\endcsname{22.8}
\expandafter\def\csname pold@abl.noweb.16k.mbpp.max\endcsname{36.4}
\expandafter\def\csname pold@abl.noweb.16k.mbpp.min\endcsname{34.7}
\expandafter\def\csname pold@abl.noweb.16k.post.a24.max\endcsname{5.6}
\expandafter\def\csname pold@abl.noweb.16k.post.a24.min\endcsname{3.3}
\expandafter\def\csname pold@abl.noweb.16k.post.a25.max\endcsname{0.0}
\expandafter\def\csname pold@abl.noweb.16k.post.a25.min\endcsname{0.0}
\expandafter\def\csname pold@abl.noweb.16k.post.amc.max\endcsname{10.0}
\expandafter\def\csname pold@abl.noweb.16k.post.amc.min\endcsname{7.5}
\expandafter\def\csname pold@abl.noweb.16k.post.avg.max\endcsname{20.1}
\expandafter\def\csname pold@abl.noweb.16k.post.avg.min\endcsname{19.6}
\expandafter\def\csname pold@abl.noweb.16k.post.gpqa.max\endcsname{23.2}
\expandafter\def\csname pold@abl.noweb.16k.post.gpqa.min\endcsname{23.1}
\expandafter\def\csname pold@abl.noweb.16k.post.gsm8k.max\endcsname{34.3}
\expandafter\def\csname pold@abl.noweb.16k.post.gsm8k.min\endcsname{33.4}
\expandafter\def\csname pold@abl.noweb.16k.post.he.max\endcsname{41.3}
\expandafter\def\csname pold@abl.noweb.16k.post.he.min\endcsname{39.8}
\expandafter\def\csname pold@abl.noweb.16k.post.ife.max\endcsname{43.8}
\expandafter\def\csname pold@abl.noweb.16k.post.ife.min\endcsname{43.5}
\expandafter\def\csname pold@abl.noweb.16k.post.jee.max\endcsname{3.7}
\expandafter\def\csname pold@abl.noweb.16k.post.jee.min\endcsname{3.6}
\expandafter\def\csname pold@abl.noweb.16k.post.lcb.max\endcsname{1.9}
\expandafter\def\csname pold@abl.noweb.16k.post.lcb.min\endcsname{1.6}
\expandafter\def\csname pold@abl.noweb.16k.post.m500.max\endcsname{22.9}
\expandafter\def\csname pold@abl.noweb.16k.post.m500.min\endcsname{22.8}
\expandafter\def\csname pold@abl.noweb.16k.post.mbpp.max\endcsname{35.7}
\expandafter\def\csname pold@abl.noweb.16k.post.mbpp.min\endcsname{34.7}
\expandafter\def\csname pold@abl.noweb.16k.sft.a24\endcsname{3.3}
\expandafter\def\csname pold@abl.noweb.16k.sft.a24.sd\endcsname{0.00}
\expandafter\def\csname pold@abl.noweb.16k.sft.a25\endcsname{0.0}
\expandafter\def\csname pold@abl.noweb.16k.sft.a25.sd\endcsname{0.00}
\expandafter\def\csname pold@abl.noweb.16k.sft.amc\endcsname{7.5}
\expandafter\def\csname pold@abl.noweb.16k.sft.amc.sd\endcsname{0.00}
\expandafter\def\csname pold@abl.noweb.16k.sft.avg\endcsname{19.6}
\expandafter\def\csname pold@abl.noweb.16k.sft.avg.sd\endcsname{0.09}
\expandafter\def\csname pold@abl.noweb.16k.sft.gpqa\endcsname{23.1}
\expandafter\def\csname pold@abl.noweb.16k.sft.gpqa.sd\endcsname{0.29}
\expandafter\def\csname pold@abl.noweb.16k.sft.gsm8k\endcsname{33.4}
\expandafter\def\csname pold@abl.noweb.16k.sft.gsm8k.sd\endcsname{0.00}
\expandafter\def\csname pold@abl.noweb.16k.sft.he\endcsname{41.3}
\expandafter\def\csname pold@abl.noweb.16k.sft.he.sd\endcsname{0.35}
\expandafter\def\csname pold@abl.noweb.16k.sft.ife\endcsname{43.5}
\expandafter\def\csname pold@abl.noweb.16k.sft.ife.sd\endcsname{0.49}
\expandafter\def\csname pold@abl.noweb.16k.sft.jee\endcsname{3.6}
\expandafter\def\csname pold@abl.noweb.16k.sft.jee.sd\endcsname{0.32}
\expandafter\def\csname pold@abl.noweb.16k.sft.lcb\endcsname{1.9}
\expandafter\def\csname pold@abl.noweb.16k.sft.lcb.sd\endcsname{0.27}
\expandafter\def\csname pold@abl.noweb.16k.sft.m500\endcsname{22.8}
\expandafter\def\csname pold@abl.noweb.16k.sft.m500.sd\endcsname{0.53}
\expandafter\def\csname pold@abl.noweb.16k.sft.mbpp\endcsname{34.7}
\expandafter\def\csname pold@abl.noweb.16k.sft.mbpp.sd\endcsname{0.12}
\expandafter\def\csname pold@abl.noweb.4k.a24.max\endcsname{1.1}
\expandafter\def\csname pold@abl.noweb.4k.a24.min\endcsname{0.0}
\expandafter\def\csname pold@abl.noweb.4k.a25.max\endcsname{0.0}
\expandafter\def\csname pold@abl.noweb.4k.a25.min\endcsname{0.0}
\expandafter\def\csname pold@abl.noweb.4k.amc.max\endcsname{14.2}
\expandafter\def\csname pold@abl.noweb.4k.amc.min\endcsname{7.5}
\expandafter\def\csname pold@abl.noweb.4k.avg.max\endcsname{20.1}
\expandafter\def\csname pold@abl.noweb.4k.avg.min\endcsname{19.0}
\expandafter\def\csname pold@abl.noweb.4k.base.a24\endcsname{1.1}
\expandafter\def\csname pold@abl.noweb.4k.base.a24.sd\endcsname{1.92}
\expandafter\def\csname pold@abl.noweb.4k.base.a25\endcsname{0.0}
\expandafter\def\csname pold@abl.noweb.4k.base.a25.sd\endcsname{0.00}
\expandafter\def\csname pold@abl.noweb.4k.base.amc\endcsname{14.2}
\expandafter\def\csname pold@abl.noweb.4k.base.amc.sd\endcsname{3.82}
\expandafter\def\csname pold@abl.noweb.4k.base.avg\endcsname{20.1}
\expandafter\def\csname pold@abl.noweb.4k.base.avg.sd\endcsname{0.43}
\expandafter\def\csname pold@abl.noweb.4k.base.gpqa\endcsname{19.9}
\expandafter\def\csname pold@abl.noweb.4k.base.gpqa.sd\endcsname{0.77}
\expandafter\def\csname pold@abl.noweb.4k.base.gsm8k\endcsname{42.7}
\expandafter\def\csname pold@abl.noweb.4k.base.gsm8k.sd\endcsname{0.00}
\expandafter\def\csname pold@abl.noweb.4k.base.he\endcsname{43.7}
\expandafter\def\csname pold@abl.noweb.4k.base.he.sd\endcsname{0.35}
\expandafter\def\csname pold@abl.noweb.4k.base.ife\endcsname{31.3}
\expandafter\def\csname pold@abl.noweb.4k.base.ife.sd\endcsname{0.26}
\expandafter\def\csname pold@abl.noweb.4k.base.jee\endcsname{3.1}
\expandafter\def\csname pold@abl.noweb.4k.base.jee.sd\endcsname{0.25}
\expandafter\def\csname pold@abl.noweb.4k.base.lcb\endcsname{4.8}
\expandafter\def\csname pold@abl.noweb.4k.base.lcb.sd\endcsname{0.41}
\expandafter\def\csname pold@abl.noweb.4k.base.m500\endcsname{27.3}
\expandafter\def\csname pold@abl.noweb.4k.base.m500.sd\endcsname{0.64}
\expandafter\def\csname pold@abl.noweb.4k.base.mbpp\endcsname{33.0}
\expandafter\def\csname pold@abl.noweb.4k.base.mbpp.sd\endcsname{0.00}
\expandafter\def\csname pold@abl.noweb.4k.dpo.a24\endcsname{0.0}
\expandafter\def\csname pold@abl.noweb.4k.dpo.a24.sd\endcsname{0.00}
\expandafter\def\csname pold@abl.noweb.4k.dpo.a25\endcsname{0.0}
\expandafter\def\csname pold@abl.noweb.4k.dpo.a25.sd\endcsname{0.00}
\expandafter\def\csname pold@abl.noweb.4k.dpo.amc\endcsname{12.5}
\expandafter\def\csname pold@abl.noweb.4k.dpo.amc.sd\endcsname{0.00}
\expandafter\def\csname pold@abl.noweb.4k.dpo.avg\endcsname{19.9}
\expandafter\def\csname pold@abl.noweb.4k.dpo.avg.sd\endcsname{0.11}
\expandafter\def\csname pold@abl.noweb.4k.dpo.gpqa\endcsname{25.6}
\expandafter\def\csname pold@abl.noweb.4k.dpo.gpqa.sd\endcsname{0.29}
\expandafter\def\csname pold@abl.noweb.4k.dpo.gsm8k\endcsname{36.6}
\expandafter\def\csname pold@abl.noweb.4k.dpo.gsm8k.sd\endcsname{0.00}
\expandafter\def\csname pold@abl.noweb.4k.dpo.he\endcsname{44.1}
\expandafter\def\csname pold@abl.noweb.4k.dpo.he.sd\endcsname{0.35}
\expandafter\def\csname pold@abl.noweb.4k.dpo.ife\endcsname{40.8}
\expandafter\def\csname pold@abl.noweb.4k.dpo.ife.sd\endcsname{0.23}
\expandafter\def\csname pold@abl.noweb.4k.dpo.jee\endcsname{4.3}
\expandafter\def\csname pold@abl.noweb.4k.dpo.jee.sd\endcsname{0.28}
\expandafter\def\csname pold@abl.noweb.4k.dpo.lcb\endcsname{0.6}
\expandafter\def\csname pold@abl.noweb.4k.dpo.lcb.sd\endcsname{0.16}
\expandafter\def\csname pold@abl.noweb.4k.dpo.m500\endcsname{16.9}
\expandafter\def\csname pold@abl.noweb.4k.dpo.m500.sd\endcsname{0.46}
\expandafter\def\csname pold@abl.noweb.4k.dpo.mbpp\endcsname{37.1}
\expandafter\def\csname pold@abl.noweb.4k.dpo.mbpp.sd\endcsname{0.23}
\expandafter\def\csname pold@abl.noweb.4k.gpqa.max\endcsname{26.3}
\expandafter\def\csname pold@abl.noweb.4k.gpqa.min\endcsname{19.9}
\expandafter\def\csname pold@abl.noweb.4k.gsm8k.max\endcsname{42.7}
\expandafter\def\csname pold@abl.noweb.4k.gsm8k.min\endcsname{35.8}
\expandafter\def\csname pold@abl.noweb.4k.he.max\endcsname{44.1}
\expandafter\def\csname pold@abl.noweb.4k.he.min\endcsname{43.7}
\expandafter\def\csname pold@abl.noweb.4k.ife.max\endcsname{40.8}
\expandafter\def\csname pold@abl.noweb.4k.ife.min\endcsname{31.3}
\expandafter\def\csname pold@abl.noweb.4k.jee.max\endcsname{4.3}
\expandafter\def\csname pold@abl.noweb.4k.jee.min\endcsname{3.1}
\expandafter\def\csname pold@abl.noweb.4k.lcb.max\endcsname{4.8}
\expandafter\def\csname pold@abl.noweb.4k.lcb.min\endcsname{0.6}
\expandafter\def\csname pold@abl.noweb.4k.m500.max\endcsname{27.3}
\expandafter\def\csname pold@abl.noweb.4k.m500.min\endcsname{13.0}
\expandafter\def\csname pold@abl.noweb.4k.mbpp.max\endcsname{37.3}
\expandafter\def\csname pold@abl.noweb.4k.mbpp.min\endcsname{33.0}
\expandafter\def\csname pold@abl.noweb.4k.post.a24.max\endcsname{0.0}
\expandafter\def\csname pold@abl.noweb.4k.post.a24.min\endcsname{0.0}
\expandafter\def\csname pold@abl.noweb.4k.post.a25.max\endcsname{0.0}
\expandafter\def\csname pold@abl.noweb.4k.post.a25.min\endcsname{0.0}
\expandafter\def\csname pold@abl.noweb.4k.post.amc.max\endcsname{12.5}
\expandafter\def\csname pold@abl.noweb.4k.post.amc.min\endcsname{7.5}
\expandafter\def\csname pold@abl.noweb.4k.post.avg.max\endcsname{19.9}
\expandafter\def\csname pold@abl.noweb.4k.post.avg.min\endcsname{19.0}
\expandafter\def\csname pold@abl.noweb.4k.post.gpqa.max\endcsname{26.3}
\expandafter\def\csname pold@abl.noweb.4k.post.gpqa.min\endcsname{25.6}
\expandafter\def\csname pold@abl.noweb.4k.post.gsm8k.max\endcsname{36.6}
\expandafter\def\csname pold@abl.noweb.4k.post.gsm8k.min\endcsname{35.8}
\expandafter\def\csname pold@abl.noweb.4k.post.he.max\endcsname{44.1}
\expandafter\def\csname pold@abl.noweb.4k.post.he.min\endcsname{44.1}
\expandafter\def\csname pold@abl.noweb.4k.post.ife.max\endcsname{40.8}
\expandafter\def\csname pold@abl.noweb.4k.post.ife.min\endcsname{40.5}
\expandafter\def\csname pold@abl.noweb.4k.post.jee.max\endcsname{4.3}
\expandafter\def\csname pold@abl.noweb.4k.post.jee.min\endcsname{3.2}
\expandafter\def\csname pold@abl.noweb.4k.post.lcb.max\endcsname{0.9}
\expandafter\def\csname pold@abl.noweb.4k.post.lcb.min\endcsname{0.6}
\expandafter\def\csname pold@abl.noweb.4k.post.m500.max\endcsname{16.9}
\expandafter\def\csname pold@abl.noweb.4k.post.m500.min\endcsname{13.0}
\expandafter\def\csname pold@abl.noweb.4k.post.mbpp.max\endcsname{37.3}
\expandafter\def\csname pold@abl.noweb.4k.post.mbpp.min\endcsname{37.1}
\expandafter\def\csname pold@abl.noweb.4k.sft.a24\endcsname{0.0}
\expandafter\def\csname pold@abl.noweb.4k.sft.a24.sd\endcsname{0.00}
\expandafter\def\csname pold@abl.noweb.4k.sft.a25\endcsname{0.0}
\expandafter\def\csname pold@abl.noweb.4k.sft.a25.sd\endcsname{0.00}
\expandafter\def\csname pold@abl.noweb.4k.sft.amc\endcsname{7.5}
\expandafter\def\csname pold@abl.noweb.4k.sft.amc.sd\endcsname{0.00}
\expandafter\def\csname pold@abl.noweb.4k.sft.avg\endcsname{19.0}
\expandafter\def\csname pold@abl.noweb.4k.sft.avg.sd\endcsname{0.04}
\expandafter\def\csname pold@abl.noweb.4k.sft.gpqa\endcsname{26.3}
\expandafter\def\csname pold@abl.noweb.4k.sft.gpqa.sd\endcsname{0.00}
\expandafter\def\csname pold@abl.noweb.4k.sft.gsm8k\endcsname{35.8}
\expandafter\def\csname pold@abl.noweb.4k.sft.gsm8k.sd\endcsname{0.00}
\expandafter\def\csname pold@abl.noweb.4k.sft.he\endcsname{44.1}
\expandafter\def\csname pold@abl.noweb.4k.sft.he.sd\endcsname{0.35}
\expandafter\def\csname pold@abl.noweb.4k.sft.ife\endcsname{40.5}
\expandafter\def\csname pold@abl.noweb.4k.sft.ife.sd\endcsname{0.20}
\expandafter\def\csname pold@abl.noweb.4k.sft.jee\endcsname{3.2}
\expandafter\def\csname pold@abl.noweb.4k.sft.jee.sd\endcsname{0.34}
\expandafter\def\csname pold@abl.noweb.4k.sft.lcb\endcsname{0.9}
\expandafter\def\csname pold@abl.noweb.4k.sft.lcb.sd\endcsname{0.16}
\expandafter\def\csname pold@abl.noweb.4k.sft.m500\endcsname{13.0}
\expandafter\def\csname pold@abl.noweb.4k.sft.m500.sd\endcsname{0.20}
\expandafter\def\csname pold@abl.noweb.4k.sft.mbpp\endcsname{37.3}
\expandafter\def\csname pold@abl.noweb.4k.sft.mbpp.sd\endcsname{0.31}
\expandafter\def\csname pold@abl.noweb.a24.max\endcsname{5.6}
\expandafter\def\csname pold@abl.noweb.a24.min\endcsname{0.0}
\expandafter\def\csname pold@abl.noweb.a25.max\endcsname{3.3}
\expandafter\def\csname pold@abl.noweb.a25.min\endcsname{0.0}
\expandafter\def\csname pold@abl.noweb.amc.max\endcsname{14.2}
\expandafter\def\csname pold@abl.noweb.amc.min\endcsname{7.5}
\expandafter\def\csname pold@abl.noweb.avg.max\endcsname{21.7}
\expandafter\def\csname pold@abl.noweb.avg.min\endcsname{19.0}
\expandafter\def\csname pold@abl.noweb.gpqa.max\endcsname{26.3}
\expandafter\def\csname pold@abl.noweb.gpqa.min\endcsname{19.9}
\expandafter\def\csname pold@abl.noweb.gsm8k.max\endcsname{44.6}
\expandafter\def\csname pold@abl.noweb.gsm8k.min\endcsname{33.4}
\expandafter\def\csname pold@abl.noweb.he.max\endcsname{44.1}
\expandafter\def\csname pold@abl.noweb.he.min\endcsname{39.0}
\expandafter\def\csname pold@abl.noweb.ife.max\endcsname{43.8}
\expandafter\def\csname pold@abl.noweb.ife.min\endcsname{31.3}
\expandafter\def\csname pold@abl.noweb.jee.max\endcsname{6.0}
\expandafter\def\csname pold@abl.noweb.jee.min\endcsname{3.1}
\expandafter\def\csname pold@abl.noweb.lcb.max\endcsname{4.8}
\expandafter\def\csname pold@abl.noweb.lcb.min\endcsname{0.6}
\expandafter\def\csname pold@abl.noweb.m500.max\endcsname{34.0}
\expandafter\def\csname pold@abl.noweb.m500.min\endcsname{13.0}
\expandafter\def\csname pold@abl.noweb.mbpp.max\endcsname{37.3}
\expandafter\def\csname pold@abl.noweb.mbpp.min\endcsname{33.0}
\expandafter\def\csname pold@abl.noweb.post.a24.max\endcsname{5.6}
\expandafter\def\csname pold@abl.noweb.post.a24.min\endcsname{0.0}
\expandafter\def\csname pold@abl.noweb.post.a25.max\endcsname{0.0}
\expandafter\def\csname pold@abl.noweb.post.a25.min\endcsname{0.0}
\expandafter\def\csname pold@abl.noweb.post.amc.max\endcsname{12.5}
\expandafter\def\csname pold@abl.noweb.post.amc.min\endcsname{7.5}
\expandafter\def\csname pold@abl.noweb.post.avg.max\endcsname{20.1}
\expandafter\def\csname pold@abl.noweb.post.avg.min\endcsname{19.0}
\expandafter\def\csname pold@abl.noweb.post.gpqa.max\endcsname{26.3}
\expandafter\def\csname pold@abl.noweb.post.gpqa.min\endcsname{23.1}
\expandafter\def\csname pold@abl.noweb.post.gsm8k.max\endcsname{36.6}
\expandafter\def\csname pold@abl.noweb.post.gsm8k.min\endcsname{33.4}
\expandafter\def\csname pold@abl.noweb.post.he.max\endcsname{44.1}
\expandafter\def\csname pold@abl.noweb.post.he.min\endcsname{39.8}
\expandafter\def\csname pold@abl.noweb.post.ife.max\endcsname{43.8}
\expandafter\def\csname pold@abl.noweb.post.ife.min\endcsname{40.5}
\expandafter\def\csname pold@abl.noweb.post.jee.max\endcsname{4.3}
\expandafter\def\csname pold@abl.noweb.post.jee.min\endcsname{3.2}
\expandafter\def\csname pold@abl.noweb.post.lcb.max\endcsname{1.9}
\expandafter\def\csname pold@abl.noweb.post.lcb.min\endcsname{0.6}
\expandafter\def\csname pold@abl.noweb.post.m500.max\endcsname{22.9}
\expandafter\def\csname pold@abl.noweb.post.m500.min\endcsname{13.0}
\expandafter\def\csname pold@abl.noweb.post.mbpp.max\endcsname{37.3}
\expandafter\def\csname pold@abl.noweb.post.mbpp.min\endcsname{34.7}
\expandafter\def\csname pold@decon.change.16k.base.a24\endcsname{\ensuremath{+0.0}}
\expandafter\def\csname pold@decon.change.16k.base.a24.abs\endcsname{0.0}
\expandafter\def\csname pold@decon.change.16k.base.a25\endcsname{\ensuremath{+3.3}}
\expandafter\def\csname pold@decon.change.16k.base.a25.abs\endcsname{3.3}
\expandafter\def\csname pold@decon.change.16k.base.amc\endcsname{\ensuremath{+6.7}}
\expandafter\def\csname pold@decon.change.16k.base.amc.abs\endcsname{6.7}
\expandafter\def\csname pold@decon.change.16k.base.avg\endcsname{\ensuremath{+1.0}}
\expandafter\def\csname pold@decon.change.16k.base.avg.abs\endcsname{1.0}
\expandafter\def\csname pold@decon.change.16k.base.gpqa\endcsname{\ensuremath{-4.5}}
\expandafter\def\csname pold@decon.change.16k.base.gpqa.abs\endcsname{4.5}
\expandafter\def\csname pold@decon.change.16k.base.gsm8k\endcsname{\ensuremath{-2.0}}
\expandafter\def\csname pold@decon.change.16k.base.gsm8k.abs\endcsname{2.0}
\expandafter\def\csname pold@decon.change.16k.base.he\endcsname{\ensuremath{+3.0}}
\expandafter\def\csname pold@decon.change.16k.base.he.abs\endcsname{3.0}
\expandafter\def\csname pold@decon.change.16k.base.ife\endcsname{\ensuremath{+0.0}}
\expandafter\def\csname pold@decon.change.16k.base.ife.abs\endcsname{0.0}
\expandafter\def\csname pold@decon.change.16k.base.jee\endcsname{\ensuremath{-5.4}}
\expandafter\def\csname pold@decon.change.16k.base.jee.abs\endcsname{5.4}
\expandafter\def\csname pold@decon.change.16k.base.lcb\endcsname{\ensuremath{+3.8}}
\expandafter\def\csname pold@decon.change.16k.base.lcb.abs\endcsname{3.8}
\expandafter\def\csname pold@decon.change.16k.base.m500\endcsname{\ensuremath{+8.4}}
\expandafter\def\csname pold@decon.change.16k.base.m500.abs\endcsname{8.4}
\expandafter\def\csname pold@decon.change.16k.base.mbpp\endcsname{\ensuremath{-1.9}}
\expandafter\def\csname pold@decon.change.16k.base.mbpp.abs\endcsname{1.9}
\expandafter\def\csname pold@decon.change.16k.dpo.a24\endcsname{\ensuremath{+3.3}}
\expandafter\def\csname pold@decon.change.16k.dpo.a24.abs\endcsname{3.3}
\expandafter\def\csname pold@decon.change.16k.dpo.a25\endcsname{\ensuremath{+1.1}}
\expandafter\def\csname pold@decon.change.16k.dpo.a25.abs\endcsname{1.1}
\expandafter\def\csname pold@decon.change.16k.dpo.amc\endcsname{\ensuremath{+17.5}}
\expandafter\def\csname pold@decon.change.16k.dpo.amc.abs\endcsname{17.5}
\expandafter\def\csname pold@decon.change.16k.dpo.avg\endcsname{\ensuremath{+2.9}}
\expandafter\def\csname pold@decon.change.16k.dpo.avg.abs\endcsname{2.9}
\expandafter\def\csname pold@decon.change.16k.dpo.gpqa\endcsname{\ensuremath{+0.0}}
\expandafter\def\csname pold@decon.change.16k.dpo.gpqa.abs\endcsname{0.0}
\expandafter\def\csname pold@decon.change.16k.dpo.gsm8k\endcsname{\ensuremath{+0.5}}
\expandafter\def\csname pold@decon.change.16k.dpo.gsm8k.abs\endcsname{0.5}
\expandafter\def\csname pold@decon.change.16k.dpo.he\endcsname{\ensuremath{-0.2}}
\expandafter\def\csname pold@decon.change.16k.dpo.he.abs\endcsname{0.2}
\expandafter\def\csname pold@decon.change.16k.dpo.ife\endcsname{\ensuremath{-3.9}}
\expandafter\def\csname pold@decon.change.16k.dpo.ife.abs\endcsname{3.9}
\expandafter\def\csname pold@decon.change.16k.dpo.jee\endcsname{\ensuremath{+2.8}}
\expandafter\def\csname pold@decon.change.16k.dpo.jee.abs\endcsname{2.8}
\expandafter\def\csname pold@decon.change.16k.dpo.lcb\endcsname{\ensuremath{+2.8}}
\expandafter\def\csname pold@decon.change.16k.dpo.lcb.abs\endcsname{2.8}
\expandafter\def\csname pold@decon.change.16k.dpo.m500\endcsname{\ensuremath{+9.7}}
\expandafter\def\csname pold@decon.change.16k.dpo.m500.abs\endcsname{9.7}
\expandafter\def\csname pold@decon.change.16k.dpo.mbpp\endcsname{\ensuremath{-2.2}}
\expandafter\def\csname pold@decon.change.16k.dpo.mbpp.abs\endcsname{2.2}
\expandafter\def\csname pold@decon.change.16k.post.a24.absmax\endcsname{3.3}
\expandafter\def\csname pold@decon.change.16k.post.a25.absmax\endcsname{3.3}
\expandafter\def\csname pold@decon.change.16k.post.amc.absmax\endcsname{17.5}
\expandafter\def\csname pold@decon.change.16k.post.avg.absmax\endcsname{2.9}
\expandafter\def\csname pold@decon.change.16k.post.gpqa.absmax\endcsname{1.2}
\expandafter\def\csname pold@decon.change.16k.post.gsm8k.absmax\endcsname{0.5}
\expandafter\def\csname pold@decon.change.16k.post.he.absmax\endcsname{1.8}
\expandafter\def\csname pold@decon.change.16k.post.ife.absmax\endcsname{4.1}
\expandafter\def\csname pold@decon.change.16k.post.jee.absmax\endcsname{2.8}
\expandafter\def\csname pold@decon.change.16k.post.lcb.absmax\endcsname{4.0}
\expandafter\def\csname pold@decon.change.16k.post.m500.absmax\endcsname{9.7}
\expandafter\def\csname pold@decon.change.16k.post.mbpp.absmax\endcsname{3.1}
\expandafter\def\csname pold@decon.change.16k.sft.a24\endcsname{\ensuremath{+3.3}}
\expandafter\def\csname pold@decon.change.16k.sft.a24.abs\endcsname{3.3}
\expandafter\def\csname pold@decon.change.16k.sft.a25\endcsname{\ensuremath{+3.3}}
\expandafter\def\csname pold@decon.change.16k.sft.a25.abs\endcsname{3.3}
\expandafter\def\csname pold@decon.change.16k.sft.amc\endcsname{\ensuremath{+15.0}}
\expandafter\def\csname pold@decon.change.16k.sft.amc.abs\endcsname{15.0}
\expandafter\def\csname pold@decon.change.16k.sft.avg\endcsname{\ensuremath{+2.7}}
\expandafter\def\csname pold@decon.change.16k.sft.avg.abs\endcsname{2.7}
\expandafter\def\csname pold@decon.change.16k.sft.gpqa\endcsname{\ensuremath{-1.2}}
\expandafter\def\csname pold@decon.change.16k.sft.gpqa.abs\endcsname{1.2}
\expandafter\def\csname pold@decon.change.16k.sft.gsm8k\endcsname{\ensuremath{-0.2}}
\expandafter\def\csname pold@decon.change.16k.sft.gsm8k.abs\endcsname{0.2}
\expandafter\def\csname pold@decon.change.16k.sft.he\endcsname{\ensuremath{+1.8}}
\expandafter\def\csname pold@decon.change.16k.sft.he.abs\endcsname{1.8}
\expandafter\def\csname pold@decon.change.16k.sft.ife\endcsname{\ensuremath{-4.1}}
\expandafter\def\csname pold@decon.change.16k.sft.ife.abs\endcsname{4.1}
\expandafter\def\csname pold@decon.change.16k.sft.jee\endcsname{\ensuremath{+1.0}}
\expandafter\def\csname pold@decon.change.16k.sft.jee.abs\endcsname{1.0}
\expandafter\def\csname pold@decon.change.16k.sft.lcb\endcsname{\ensuremath{+4.0}}
\expandafter\def\csname pold@decon.change.16k.sft.lcb.abs\endcsname{4.0}
\expandafter\def\csname pold@decon.change.16k.sft.m500\endcsname{\ensuremath{+9.7}}
\expandafter\def\csname pold@decon.change.16k.sft.m500.abs\endcsname{9.7}
\expandafter\def\csname pold@decon.change.16k.sft.mbpp\endcsname{\ensuremath{-3.1}}
\expandafter\def\csname pold@decon.change.16k.sft.mbpp.abs\endcsname{3.1}
\expandafter\def\csname pold@decon.change.4k.base.a24\endcsname{\ensuremath{+0.0}}
\expandafter\def\csname pold@decon.change.4k.base.a24.abs\endcsname{0.0}
\expandafter\def\csname pold@decon.change.4k.base.a25\endcsname{\ensuremath{+7.8}}
\expandafter\def\csname pold@decon.change.4k.base.a25.abs\endcsname{7.8}
\expandafter\def\csname pold@decon.change.4k.base.amc\endcsname{\ensuremath{-8.3}}
\expandafter\def\csname pold@decon.change.4k.base.amc.abs\endcsname{8.3}
\expandafter\def\csname pold@decon.change.4k.base.avg\endcsname{\ensuremath{-5.1}}
\expandafter\def\csname pold@decon.change.4k.base.avg.abs\endcsname{5.1}
\expandafter\def\csname pold@decon.change.4k.base.gpqa\endcsname{\ensuremath{-0.7}}
\expandafter\def\csname pold@decon.change.4k.base.gpqa.abs\endcsname{0.7}
\expandafter\def\csname pold@decon.change.4k.base.gsm8k\endcsname{\ensuremath{+0.5}}
\expandafter\def\csname pold@decon.change.4k.base.gsm8k.abs\endcsname{0.5}
\expandafter\def\csname pold@decon.change.4k.base.he\endcsname{\ensuremath{-32.9}}
\expandafter\def\csname pold@decon.change.4k.base.he.abs\endcsname{32.9}
\expandafter\def\csname pold@decon.change.4k.base.ife\endcsname{\ensuremath{-1.6}}
\expandafter\def\csname pold@decon.change.4k.base.ife.abs\endcsname{1.6}
\expandafter\def\csname pold@decon.change.4k.base.jee\endcsname{\ensuremath{-2.7}}
\expandafter\def\csname pold@decon.change.4k.base.jee.abs\endcsname{2.7}
\expandafter\def\csname pold@decon.change.4k.base.lcb\endcsname{\ensuremath{+1.4}}
\expandafter\def\csname pold@decon.change.4k.base.lcb.abs\endcsname{1.4}
\expandafter\def\csname pold@decon.change.4k.base.m500\endcsname{\ensuremath{+4.1}}
\expandafter\def\csname pold@decon.change.4k.base.m500.abs\endcsname{4.1}
\expandafter\def\csname pold@decon.change.4k.base.mbpp\endcsname{\ensuremath{-24.0}}
\expandafter\def\csname pold@decon.change.4k.base.mbpp.abs\endcsname{24.0}
\expandafter\def\csname pold@decon.change.4k.dpo.a24\endcsname{\ensuremath{-1.1}}
\expandafter\def\csname pold@decon.change.4k.dpo.a24.abs\endcsname{1.1}
\expandafter\def\csname pold@decon.change.4k.dpo.a25\endcsname{\ensuremath{+3.3}}
\expandafter\def\csname pold@decon.change.4k.dpo.a25.abs\endcsname{3.3}
\expandafter\def\csname pold@decon.change.4k.dpo.amc\endcsname{\ensuremath{+0.8}}
\expandafter\def\csname pold@decon.change.4k.dpo.amc.abs\endcsname{0.8}
\expandafter\def\csname pold@decon.change.4k.dpo.avg\endcsname{\ensuremath{-1.2}}
\expandafter\def\csname pold@decon.change.4k.dpo.avg.abs\endcsname{1.2}
\expandafter\def\csname pold@decon.change.4k.dpo.gpqa\endcsname{\ensuremath{-6.6}}
\expandafter\def\csname pold@decon.change.4k.dpo.gpqa.abs\endcsname{6.6}
\expandafter\def\csname pold@decon.change.4k.dpo.gsm8k\endcsname{\ensuremath{-0.9}}
\expandafter\def\csname pold@decon.change.4k.dpo.gsm8k.abs\endcsname{0.9}
\expandafter\def\csname pold@decon.change.4k.dpo.he\endcsname{\ensuremath{-8.9}}
\expandafter\def\csname pold@decon.change.4k.dpo.he.abs\endcsname{8.9}
\expandafter\def\csname pold@decon.change.4k.dpo.ife\endcsname{\ensuremath{-2.0}}
\expandafter\def\csname pold@decon.change.4k.dpo.ife.abs\endcsname{2.0}
\expandafter\def\csname pold@decon.change.4k.dpo.jee\endcsname{\ensuremath{+1.2}}
\expandafter\def\csname pold@decon.change.4k.dpo.jee.abs\endcsname{1.2}
\expandafter\def\csname pold@decon.change.4k.dpo.lcb\endcsname{\ensuremath{-6.5}}
\expandafter\def\csname pold@decon.change.4k.dpo.lcb.abs\endcsname{6.5}
\expandafter\def\csname pold@decon.change.4k.dpo.m500\endcsname{\ensuremath{+10.2}}
\expandafter\def\csname pold@decon.change.4k.dpo.m500.abs\endcsname{10.2}
\expandafter\def\csname pold@decon.change.4k.dpo.mbpp\endcsname{\ensuremath{-2.5}}
\expandafter\def\csname pold@decon.change.4k.dpo.mbpp.abs\endcsname{2.5}
\expandafter\def\csname pold@decon.change.4k.post.a24.absmax\endcsname{3.3}
\expandafter\def\csname pold@decon.change.4k.post.a25.absmax\endcsname{3.3}
\expandafter\def\csname pold@decon.change.4k.post.amc.absmax\endcsname{2.5}
\expandafter\def\csname pold@decon.change.4k.post.avg.absmax\endcsname{1.2}
\expandafter\def\csname pold@decon.change.4k.post.gpqa.absmax\endcsname{6.6}
\expandafter\def\csname pold@decon.change.4k.post.gsm8k.absmax\endcsname{0.9}
\expandafter\def\csname pold@decon.change.4k.post.he.absmax\endcsname{8.9}
\expandafter\def\csname pold@decon.change.4k.post.ife.absmax\endcsname{2.0}
\expandafter\def\csname pold@decon.change.4k.post.jee.absmax\endcsname{1.2}
\expandafter\def\csname pold@decon.change.4k.post.lcb.absmax\endcsname{6.5}
\expandafter\def\csname pold@decon.change.4k.post.m500.absmax\endcsname{10.2}
\expandafter\def\csname pold@decon.change.4k.post.mbpp.absmax\endcsname{2.8}
\expandafter\def\csname pold@decon.change.4k.sft.a24\endcsname{\ensuremath{-3.3}}
\expandafter\def\csname pold@decon.change.4k.sft.a24.abs\endcsname{3.3}
\expandafter\def\csname pold@decon.change.4k.sft.a25\endcsname{\ensuremath{+0.0}}
\expandafter\def\csname pold@decon.change.4k.sft.a25.abs\endcsname{0.0}
\expandafter\def\csname pold@decon.change.4k.sft.amc\endcsname{\ensuremath{+2.5}}
\expandafter\def\csname pold@decon.change.4k.sft.amc.abs\endcsname{2.5}
\expandafter\def\csname pold@decon.change.4k.sft.avg\endcsname{\ensuremath{-1.2}}
\expandafter\def\csname pold@decon.change.4k.sft.avg.abs\endcsname{1.2}
\expandafter\def\csname pold@decon.change.4k.sft.gpqa\endcsname{\ensuremath{-6.1}}
\expandafter\def\csname pold@decon.change.4k.sft.gpqa.abs\endcsname{6.1}
\expandafter\def\csname pold@decon.change.4k.sft.gsm8k\endcsname{\ensuremath{-0.2}}
\expandafter\def\csname pold@decon.change.4k.sft.gsm8k.abs\endcsname{0.2}
\expandafter\def\csname pold@decon.change.4k.sft.he\endcsname{\ensuremath{-7.1}}
\expandafter\def\csname pold@decon.change.4k.sft.he.abs\endcsname{7.1}
\expandafter\def\csname pold@decon.change.4k.sft.ife\endcsname{\ensuremath{-1.3}}
\expandafter\def\csname pold@decon.change.4k.sft.ife.abs\endcsname{1.3}
\expandafter\def\csname pold@decon.change.4k.sft.jee\endcsname{\ensuremath{+0.7}}
\expandafter\def\csname pold@decon.change.4k.sft.jee.abs\endcsname{0.7}
\expandafter\def\csname pold@decon.change.4k.sft.lcb\endcsname{\ensuremath{-5.8}}
\expandafter\def\csname pold@decon.change.4k.sft.lcb.abs\endcsname{5.8}
\expandafter\def\csname pold@decon.change.4k.sft.m500\endcsname{\ensuremath{+9.8}}
\expandafter\def\csname pold@decon.change.4k.sft.m500.abs\endcsname{9.8}
\expandafter\def\csname pold@decon.change.4k.sft.mbpp\endcsname{\ensuremath{-2.8}}
\expandafter\def\csname pold@decon.change.4k.sft.mbpp.abs\endcsname{2.8}
\expandafter\def\csname pold@decon.clean.16k.base.a24\endcsname{1.1}
\expandafter\def\csname pold@decon.clean.16k.base.a24.sd\endcsname{1.92}
\expandafter\def\csname pold@decon.clean.16k.base.a25\endcsname{3.3}
\expandafter\def\csname pold@decon.clean.16k.base.a25.sd\endcsname{0.00}
\expandafter\def\csname pold@decon.clean.16k.base.amc\endcsname{23.3}
\expandafter\def\csname pold@decon.clean.16k.base.amc.sd\endcsname{8.04}
\expandafter\def\csname pold@decon.clean.16k.base.avg\endcsname{29.1}
\expandafter\def\csname pold@decon.clean.16k.base.avg.sd\endcsname{0.69}
\expandafter\def\csname pold@decon.clean.16k.base.gpqa\endcsname{23.4}
\expandafter\def\csname pold@decon.clean.16k.base.gpqa.sd\endcsname{0.29}
\expandafter\def\csname pold@decon.clean.16k.base.gsm8k\endcsname{60.0}
\expandafter\def\csname pold@decon.clean.16k.base.gsm8k.sd\endcsname{0.00}
\expandafter\def\csname pold@decon.clean.16k.base.he\endcsname{54.1}
\expandafter\def\csname pold@decon.clean.16k.base.he.sd\endcsname{0.35}
\expandafter\def\csname pold@decon.clean.16k.base.ife\endcsname{47.7}
\expandafter\def\csname pold@decon.clean.16k.base.ife.sd\endcsname{0.34}
\expandafter\def\csname pold@decon.clean.16k.base.jee\endcsname{8.0}
\expandafter\def\csname pold@decon.clean.16k.base.jee.sd\endcsname{0.24}
\expandafter\def\csname pold@decon.clean.16k.base.lcb\endcsname{11.5}
\expandafter\def\csname pold@decon.clean.16k.base.lcb.sd\endcsname{0.16}
\expandafter\def\csname pold@decon.clean.16k.base.m500\endcsname{47.0}
\expandafter\def\csname pold@decon.clean.16k.base.m500.sd\endcsname{0.53}
\expandafter\def\csname pold@decon.clean.16k.base.mbpp\endcsname{40.1}
\expandafter\def\csname pold@decon.clean.16k.base.mbpp.sd\endcsname{0.23}
\expandafter\def\csname pold@decon.clean.16k.dpo.a24\endcsname{3.3}
\expandafter\def\csname pold@decon.clean.16k.dpo.a24.sd\endcsname{0.00}
\expandafter\def\csname pold@decon.clean.16k.dpo.a25\endcsname{1.1}
\expandafter\def\csname pold@decon.clean.16k.dpo.a25.sd\endcsname{1.92}
\expandafter\def\csname pold@decon.clean.16k.dpo.amc\endcsname{17.5}
\expandafter\def\csname pold@decon.clean.16k.dpo.amc.sd\endcsname{0.00}
\expandafter\def\csname pold@decon.clean.16k.dpo.avg\endcsname{26.9}
\expandafter\def\csname pold@decon.clean.16k.dpo.avg.sd\endcsname{0.04}
\expandafter\def\csname pold@decon.clean.16k.dpo.gpqa\endcsname{23.4}
\expandafter\def\csname pold@decon.clean.16k.dpo.gpqa.sd\endcsname{0.29}
\expandafter\def\csname pold@decon.clean.16k.dpo.gsm8k\endcsname{52.6}
\expandafter\def\csname pold@decon.clean.16k.dpo.gsm8k.sd\endcsname{0.00}
\expandafter\def\csname pold@decon.clean.16k.dpo.he\endcsname{52.6}
\expandafter\def\csname pold@decon.clean.16k.dpo.he.sd\endcsname{0.70}
\expandafter\def\csname pold@decon.clean.16k.dpo.ife\endcsname{52.6}
\expandafter\def\csname pold@decon.clean.16k.dpo.ife.sd\endcsname{0.60}
\expandafter\def\csname pold@decon.clean.16k.dpo.jee\endcsname{6.2}
\expandafter\def\csname pold@decon.clean.16k.dpo.jee.sd\endcsname{0.20}
\expandafter\def\csname pold@decon.clean.16k.dpo.lcb\endcsname{9.4}
\expandafter\def\csname pold@decon.clean.16k.dpo.lcb.sd\endcsname{0.31}
\expandafter\def\csname pold@decon.clean.16k.dpo.m500\endcsname{37.0}
\expandafter\def\csname pold@decon.clean.16k.dpo.m500.sd\endcsname{0.80}
\expandafter\def\csname pold@decon.clean.16k.dpo.mbpp\endcsname{40.3}
\expandafter\def\csname pold@decon.clean.16k.dpo.mbpp.sd\endcsname{0.12}
\expandafter\def\csname pold@decon.clean.16k.sft.a24\endcsname{3.3}
\expandafter\def\csname pold@decon.clean.16k.sft.a24.sd\endcsname{0.00}
\expandafter\def\csname pold@decon.clean.16k.sft.a25\endcsname{3.3}
\expandafter\def\csname pold@decon.clean.16k.sft.a25.sd\endcsname{0.00}
\expandafter\def\csname pold@decon.clean.16k.sft.amc\endcsname{15.0}
\expandafter\def\csname pold@decon.clean.16k.sft.amc.sd\endcsname{0.00}
\expandafter\def\csname pold@decon.clean.16k.sft.avg\endcsname{26.6}
\expandafter\def\csname pold@decon.clean.16k.sft.avg.sd\endcsname{0.11}
\expandafter\def\csname pold@decon.clean.16k.sft.gpqa\endcsname{23.4}
\expandafter\def\csname pold@decon.clean.16k.sft.gpqa.sd\endcsname{0.29}
\expandafter\def\csname pold@decon.clean.16k.sft.gsm8k\endcsname{51.6}
\expandafter\def\csname pold@decon.clean.16k.sft.gsm8k.sd\endcsname{0.00}
\expandafter\def\csname pold@decon.clean.16k.sft.he\endcsname{54.1}
\expandafter\def\csname pold@decon.clean.16k.sft.he.sd\endcsname{0.35}
\expandafter\def\csname pold@decon.clean.16k.sft.ife\endcsname{51.9}
\expandafter\def\csname pold@decon.clean.16k.sft.ife.sd\endcsname{0.46}
\expandafter\def\csname pold@decon.clean.16k.sft.jee\endcsname{5.1}
\expandafter\def\csname pold@decon.clean.16k.sft.jee.sd\endcsname{0.27}
\expandafter\def\csname pold@decon.clean.16k.sft.lcb\endcsname{9.7}
\expandafter\def\csname pold@decon.clean.16k.sft.lcb.sd\endcsname{0.16}
\expandafter\def\csname pold@decon.clean.16k.sft.m500\endcsname{35.0}
\expandafter\def\csname pold@decon.clean.16k.sft.m500.sd\endcsname{0.53}
\expandafter\def\csname pold@decon.clean.16k.sft.mbpp\endcsname{40.4}
\expandafter\def\csname pold@decon.clean.16k.sft.mbpp.sd\endcsname{0.35}
\expandafter\def\csname pold@decon.clean.4k.base.a24\endcsname{0.0}
\expandafter\def\csname pold@decon.clean.4k.base.a24.sd\endcsname{0.00}
\expandafter\def\csname pold@decon.clean.4k.base.a25\endcsname{7.8}
\expandafter\def\csname pold@decon.clean.4k.base.a25.sd\endcsname{5.09}
\expandafter\def\csname pold@decon.clean.4k.base.amc\endcsname{5.0}
\expandafter\def\csname pold@decon.clean.4k.base.amc.sd\endcsname{0.00}
\expandafter\def\csname pold@decon.clean.4k.base.avg\endcsname{17.0}
\expandafter\def\csname pold@decon.clean.4k.base.avg.sd\endcsname{0.38}
\expandafter\def\csname pold@decon.clean.4k.base.gpqa\endcsname{24.4}
\expandafter\def\csname pold@decon.clean.4k.base.gpqa.sd\endcsname{0.77}
\expandafter\def\csname pold@decon.clean.4k.base.gsm8k\endcsname{54.1}
\expandafter\def\csname pold@decon.clean.4k.base.gsm8k.sd\endcsname{0.00}
\expandafter\def\csname pold@decon.clean.4k.base.he\endcsname{13.6}
\expandafter\def\csname pold@decon.clean.4k.base.he.sd\endcsname{0.93}
\expandafter\def\csname pold@decon.clean.4k.base.ife\endcsname{34.7}
\expandafter\def\csname pold@decon.clean.4k.base.ife.sd\endcsname{0.13}
\expandafter\def\csname pold@decon.clean.4k.base.jee\endcsname{2.9}
\expandafter\def\csname pold@decon.clean.4k.base.jee.sd\endcsname{0.51}
\expandafter\def\csname pold@decon.clean.4k.base.lcb\endcsname{7.7}
\expandafter\def\csname pold@decon.clean.4k.base.lcb.sd\endcsname{0.16}
\expandafter\def\csname pold@decon.clean.4k.base.m500\endcsname{17.8}
\expandafter\def\csname pold@decon.clean.4k.base.m500.sd\endcsname{0.72}
\expandafter\def\csname pold@decon.clean.4k.base.mbpp\endcsname{19.5}
\expandafter\def\csname pold@decon.clean.4k.base.mbpp.sd\endcsname{0.12}
\expandafter\def\csname pold@decon.clean.4k.dpo.a24\endcsname{0.0}
\expandafter\def\csname pold@decon.clean.4k.dpo.a24.sd\endcsname{0.00}
\expandafter\def\csname pold@decon.clean.4k.dpo.a25\endcsname{3.3}
\expandafter\def\csname pold@decon.clean.4k.dpo.a25.sd\endcsname{0.00}
\expandafter\def\csname pold@decon.clean.4k.dpo.amc\endcsname{10.8}
\expandafter\def\csname pold@decon.clean.4k.dpo.amc.sd\endcsname{1.44}
\expandafter\def\csname pold@decon.clean.4k.dpo.avg\endcsname{23.6}
\expandafter\def\csname pold@decon.clean.4k.dpo.avg.sd\endcsname{0.17}
\expandafter\def\csname pold@decon.clean.4k.dpo.gpqa\endcsname{21.2}
\expandafter\def\csname pold@decon.clean.4k.dpo.gpqa.sd\endcsname{0.00}
\expandafter\def\csname pold@decon.clean.4k.dpo.gsm8k\endcsname{50.2}
\expandafter\def\csname pold@decon.clean.4k.dpo.gsm8k.sd\endcsname{0.00}
\expandafter\def\csname pold@decon.clean.4k.dpo.he\endcsname{47.4}
\expandafter\def\csname pold@decon.clean.4k.dpo.he.sd\endcsname{0.35}
\expandafter\def\csname pold@decon.clean.4k.dpo.ife\endcsname{49.8}
\expandafter\def\csname pold@decon.clean.4k.dpo.ife.sd\endcsname{0.08}
\expandafter\def\csname pold@decon.clean.4k.dpo.jee\endcsname{4.5}
\expandafter\def\csname pold@decon.clean.4k.dpo.jee.sd\endcsname{0.34}
\expandafter\def\csname pold@decon.clean.4k.dpo.lcb\endcsname{1.0}
\expandafter\def\csname pold@decon.clean.4k.dpo.lcb.sd\endcsname{0.16}
\expandafter\def\csname pold@decon.clean.4k.dpo.m500\endcsname{30.5}
\expandafter\def\csname pold@decon.clean.4k.dpo.m500.sd\endcsname{0.12}
\expandafter\def\csname pold@decon.clean.4k.dpo.mbpp\endcsname{41.2}
\expandafter\def\csname pold@decon.clean.4k.dpo.mbpp.sd\endcsname{0.20}
\expandafter\def\csname pold@decon.clean.4k.sft.a24\endcsname{0.0}
\expandafter\def\csname pold@decon.clean.4k.sft.a24.sd\endcsname{0.00}
\expandafter\def\csname pold@decon.clean.4k.sft.a25\endcsname{0.0}
\expandafter\def\csname pold@decon.clean.4k.sft.a25.sd\endcsname{0.00}
\expandafter\def\csname pold@decon.clean.4k.sft.amc\endcsname{12.5}
\expandafter\def\csname pold@decon.clean.4k.sft.amc.sd\endcsname{0.00}
\expandafter\def\csname pold@decon.clean.4k.sft.avg\endcsname{22.7}
\expandafter\def\csname pold@decon.clean.4k.sft.avg.sd\endcsname{0.14}
\expandafter\def\csname pold@decon.clean.4k.sft.gpqa\endcsname{20.7}
\expandafter\def\csname pold@decon.clean.4k.sft.gpqa.sd\endcsname{0.87}
\expandafter\def\csname pold@decon.clean.4k.sft.gsm8k\endcsname{49.9}
\expandafter\def\csname pold@decon.clean.4k.sft.gsm8k.sd\endcsname{0.00}
\expandafter\def\csname pold@decon.clean.4k.sft.he\endcsname{44.3}
\expandafter\def\csname pold@decon.clean.4k.sft.he.sd\endcsname{0.70}
\expandafter\def\csname pold@decon.clean.4k.sft.ife\endcsname{48.0}
\expandafter\def\csname pold@decon.clean.4k.sft.ife.sd\endcsname{0.08}
\expandafter\def\csname pold@decon.clean.4k.sft.jee\endcsname{3.7}
\expandafter\def\csname pold@decon.clean.4k.sft.jee.sd\endcsname{0.55}
\expandafter\def\csname pold@decon.clean.4k.sft.lcb\endcsname{1.2}
\expandafter\def\csname pold@decon.clean.4k.sft.lcb.sd\endcsname{0.16}
\expandafter\def\csname pold@decon.clean.4k.sft.m500\endcsname{29.5}
\expandafter\def\csname pold@decon.clean.4k.sft.m500.sd\endcsname{0.23}
\expandafter\def\csname pold@decon.clean.4k.sft.mbpp\endcsname{39.9}
\expandafter\def\csname pold@decon.clean.4k.sft.mbpp.sd\endcsname{0.23}
\expandafter\def\csname pold@decon.orig.16k.base.a24\endcsname{1.1}
\expandafter\def\csname pold@decon.orig.16k.base.a24.sd\endcsname{1.92}
\expandafter\def\csname pold@decon.orig.16k.base.a25\endcsname{0.0}
\expandafter\def\csname pold@decon.orig.16k.base.a25.sd\endcsname{0.00}
\expandafter\def\csname pold@decon.orig.16k.base.amc\endcsname{16.7}
\expandafter\def\csname pold@decon.orig.16k.base.amc.sd\endcsname{2.89}
\expandafter\def\csname pold@decon.orig.16k.base.avg\endcsname{28.0}
\expandafter\def\csname pold@decon.orig.16k.base.avg.sd\endcsname{0.29}
\expandafter\def\csname pold@decon.orig.16k.base.gpqa\endcsname{27.9}
\expandafter\def\csname pold@decon.orig.16k.base.gpqa.sd\endcsname{1.27}
\expandafter\def\csname pold@decon.orig.16k.base.gsm8k\endcsname{62.0}
\expandafter\def\csname pold@decon.orig.16k.base.gsm8k.sd\endcsname{0.00}
\expandafter\def\csname pold@decon.orig.16k.base.he\endcsname{51.0}
\expandafter\def\csname pold@decon.orig.16k.base.he.sd\endcsname{0.35}
\expandafter\def\csname pold@decon.orig.16k.base.ife\endcsname{47.7}
\expandafter\def\csname pold@decon.orig.16k.base.ife.sd\endcsname{0.38}
\expandafter\def\csname pold@decon.orig.16k.base.jee\endcsname{13.4}
\expandafter\def\csname pold@decon.orig.16k.base.jee.sd\endcsname{0.59}
\expandafter\def\csname pold@decon.orig.16k.base.lcb\endcsname{7.7}
\expandafter\def\csname pold@decon.orig.16k.base.lcb.sd\endcsname{0.56}
\expandafter\def\csname pold@decon.orig.16k.base.m500\endcsname{38.6}
\expandafter\def\csname pold@decon.orig.16k.base.m500.sd\endcsname{0.35}
\expandafter\def\csname pold@decon.orig.16k.base.mbpp\endcsname{42.0}
\expandafter\def\csname pold@decon.orig.16k.base.mbpp.sd\endcsname{0.35}
\expandafter\def\csname pold@decon.orig.16k.dpo.a24\endcsname{0.0}
\expandafter\def\csname pold@decon.orig.16k.dpo.a24.sd\endcsname{0.00}
\expandafter\def\csname pold@decon.orig.16k.dpo.a25\endcsname{0.0}
\expandafter\def\csname pold@decon.orig.16k.dpo.a25.sd\endcsname{0.00}
\expandafter\def\csname pold@decon.orig.16k.dpo.amc\endcsname{0.0}
\expandafter\def\csname pold@decon.orig.16k.dpo.amc.sd\endcsname{0.00}
\expandafter\def\csname pold@decon.orig.16k.dpo.avg\endcsname{24.1}
\expandafter\def\csname pold@decon.orig.16k.dpo.avg.sd\endcsname{0.03}
\expandafter\def\csname pold@decon.orig.16k.dpo.gpqa\endcsname{23.4}
\expandafter\def\csname pold@decon.orig.16k.dpo.gpqa.sd\endcsname{0.77}
\expandafter\def\csname pold@decon.orig.16k.dpo.gsm8k\endcsname{52.2}
\expandafter\def\csname pold@decon.orig.16k.dpo.gsm8k.sd\endcsname{0.00}
\expandafter\def\csname pold@decon.orig.16k.dpo.he\endcsname{52.8}
\expandafter\def\csname pold@decon.orig.16k.dpo.he.sd\endcsname{0.35}
\expandafter\def\csname pold@decon.orig.16k.dpo.ife\endcsname{56.5}
\expandafter\def\csname pold@decon.orig.16k.dpo.ife.sd\endcsname{0.78}
\expandafter\def\csname pold@decon.orig.16k.dpo.jee\endcsname{3.4}
\expandafter\def\csname pold@decon.orig.16k.dpo.jee.sd\endcsname{0.20}
\expandafter\def\csname pold@decon.orig.16k.dpo.lcb\endcsname{6.6}
\expandafter\def\csname pold@decon.orig.16k.dpo.lcb.sd\endcsname{0.16}
\expandafter\def\csname pold@decon.orig.16k.dpo.m500\endcsname{27.3}
\expandafter\def\csname pold@decon.orig.16k.dpo.m500.sd\endcsname{0.42}
\expandafter\def\csname pold@decon.orig.16k.dpo.mbpp\endcsname{42.5}
\expandafter\def\csname pold@decon.orig.16k.dpo.mbpp.sd\endcsname{0.42}
\expandafter\def\csname pold@decon.orig.16k.sft.a24\endcsname{0.0}
\expandafter\def\csname pold@decon.orig.16k.sft.a24.sd\endcsname{0.00}
\expandafter\def\csname pold@decon.orig.16k.sft.a25\endcsname{0.0}
\expandafter\def\csname pold@decon.orig.16k.sft.a25.sd\endcsname{0.00}
\expandafter\def\csname pold@decon.orig.16k.sft.amc\endcsname{0.0}
\expandafter\def\csname pold@decon.orig.16k.sft.amc.sd\endcsname{0.00}
\expandafter\def\csname pold@decon.orig.16k.sft.avg\endcsname{23.9}
\expandafter\def\csname pold@decon.orig.16k.sft.avg.sd\endcsname{0.08}
\expandafter\def\csname pold@decon.orig.16k.sft.gpqa\endcsname{24.6}
\expandafter\def\csname pold@decon.orig.16k.sft.gpqa.sd\endcsname{0.29}
\expandafter\def\csname pold@decon.orig.16k.sft.gsm8k\endcsname{51.8}
\expandafter\def\csname pold@decon.orig.16k.sft.gsm8k.sd\endcsname{0.00}
\expandafter\def\csname pold@decon.orig.16k.sft.he\endcsname{52.2}
\expandafter\def\csname pold@decon.orig.16k.sft.he.sd\endcsname{0.35}
\expandafter\def\csname pold@decon.orig.16k.sft.ife\endcsname{56.0}
\expandafter\def\csname pold@decon.orig.16k.sft.ife.sd\endcsname{0.38}
\expandafter\def\csname pold@decon.orig.16k.sft.jee\endcsname{4.1}
\expandafter\def\csname pold@decon.orig.16k.sft.jee.sd\endcsname{0.47}
\expandafter\def\csname pold@decon.orig.16k.sft.lcb\endcsname{5.7}
\expandafter\def\csname pold@decon.orig.16k.sft.lcb.sd\endcsname{0.00}
\expandafter\def\csname pold@decon.orig.16k.sft.m500\endcsname{25.3}
\expandafter\def\csname pold@decon.orig.16k.sft.m500.sd\endcsname{0.12}
\expandafter\def\csname pold@decon.orig.16k.sft.mbpp\endcsname{43.5}
\expandafter\def\csname pold@decon.orig.16k.sft.mbpp.sd\endcsname{0.12}
\expandafter\def\csname pold@decon.orig.4k.base.a24\endcsname{0.0}
\expandafter\def\csname pold@decon.orig.4k.base.a24.sd\endcsname{0.00}
\expandafter\def\csname pold@decon.orig.4k.base.a25\endcsname{0.0}
\expandafter\def\csname pold@decon.orig.4k.base.a25.sd\endcsname{0.00}
\expandafter\def\csname pold@decon.orig.4k.base.amc\endcsname{13.3}
\expandafter\def\csname pold@decon.orig.4k.base.amc.sd\endcsname{1.44}
\expandafter\def\csname pold@decon.orig.4k.base.avg\endcsname{22.2}
\expandafter\def\csname pold@decon.orig.4k.base.avg.sd\endcsname{0.14}
\expandafter\def\csname pold@decon.orig.4k.base.gpqa\endcsname{25.1}
\expandafter\def\csname pold@decon.orig.4k.base.gpqa.sd\endcsname{1.27}
\expandafter\def\csname pold@decon.orig.4k.base.gsm8k\endcsname{53.6}
\expandafter\def\csname pold@decon.orig.4k.base.gsm8k.sd\endcsname{0.00}
\expandafter\def\csname pold@decon.orig.4k.base.he\endcsname{46.5}
\expandafter\def\csname pold@decon.orig.4k.base.he.sd\endcsname{0.35}
\expandafter\def\csname pold@decon.orig.4k.base.ife\endcsname{36.4}
\expandafter\def\csname pold@decon.orig.4k.base.ife.sd\endcsname{0.08}
\expandafter\def\csname pold@decon.orig.4k.base.jee\endcsname{5.6}
\expandafter\def\csname pold@decon.orig.4k.base.jee.sd\endcsname{0.29}
\expandafter\def\csname pold@decon.orig.4k.base.lcb\endcsname{6.3}
\expandafter\def\csname pold@decon.orig.4k.base.lcb.sd\endcsname{0.41}
\expandafter\def\csname pold@decon.orig.4k.base.m500\endcsname{13.7}
\expandafter\def\csname pold@decon.orig.4k.base.m500.sd\endcsname{0.23}
\expandafter\def\csname pold@decon.orig.4k.base.mbpp\endcsname{43.5}
\expandafter\def\csname pold@decon.orig.4k.base.mbpp.sd\endcsname{0.42}
\expandafter\def\csname pold@decon.orig.4k.dpo.a24\endcsname{1.1}
\expandafter\def\csname pold@decon.orig.4k.dpo.a24.sd\endcsname{1.92}
\expandafter\def\csname pold@decon.orig.4k.dpo.a25\endcsname{0.0}
\expandafter\def\csname pold@decon.orig.4k.dpo.a25.sd\endcsname{0.00}
\expandafter\def\csname pold@decon.orig.4k.dpo.amc\endcsname{10.0}
\expandafter\def\csname pold@decon.orig.4k.dpo.amc.sd\endcsname{0.00}
\expandafter\def\csname pold@decon.orig.4k.dpo.avg\endcsname{24.8}
\expandafter\def\csname pold@decon.orig.4k.dpo.avg.sd\endcsname{0.22}
\expandafter\def\csname pold@decon.orig.4k.dpo.gpqa\endcsname{27.8}
\expandafter\def\csname pold@decon.orig.4k.dpo.gpqa.sd\endcsname{0.00}
\expandafter\def\csname pold@decon.orig.4k.dpo.gsm8k\endcsname{51.1}
\expandafter\def\csname pold@decon.orig.4k.dpo.gsm8k.sd\endcsname{0.00}
\expandafter\def\csname pold@decon.orig.4k.dpo.he\endcsname{56.3}
\expandafter\def\csname pold@decon.orig.4k.dpo.he.sd\endcsname{0.70}
\expandafter\def\csname pold@decon.orig.4k.dpo.ife\endcsname{51.8}
\expandafter\def\csname pold@decon.orig.4k.dpo.ife.sd\endcsname{0.64}
\expandafter\def\csname pold@decon.orig.4k.dpo.jee\endcsname{3.3}
\expandafter\def\csname pold@decon.orig.4k.dpo.jee.sd\endcsname{0.23}
\expandafter\def\csname pold@decon.orig.4k.dpo.lcb\endcsname{7.5}
\expandafter\def\csname pold@decon.orig.4k.dpo.lcb.sd\endcsname{0.16}
\expandafter\def\csname pold@decon.orig.4k.dpo.m500\endcsname{20.3}
\expandafter\def\csname pold@decon.orig.4k.dpo.m500.sd\endcsname{0.42}
\expandafter\def\csname pold@decon.orig.4k.dpo.mbpp\endcsname{43.7}
\expandafter\def\csname pold@decon.orig.4k.dpo.mbpp.sd\endcsname{0.12}
\expandafter\def\csname pold@decon.orig.4k.sft.a24\endcsname{3.3}
\expandafter\def\csname pold@decon.orig.4k.sft.a24.sd\endcsname{0.00}
\expandafter\def\csname pold@decon.orig.4k.sft.a25\endcsname{0.0}
\expandafter\def\csname pold@decon.orig.4k.sft.a25.sd\endcsname{0.00}
\expandafter\def\csname pold@decon.orig.4k.sft.amc\endcsname{10.0}
\expandafter\def\csname pold@decon.orig.4k.sft.amc.sd\endcsname{2.50}
\expandafter\def\csname pold@decon.orig.4k.sft.avg\endcsname{23.9}
\expandafter\def\csname pold@decon.orig.4k.sft.avg.sd\endcsname{0.21}
\expandafter\def\csname pold@decon.orig.4k.sft.gpqa\endcsname{26.8}
\expandafter\def\csname pold@decon.orig.4k.sft.gpqa.sd\endcsname{0.87}
\expandafter\def\csname pold@decon.orig.4k.sft.gsm8k\endcsname{50.0}
\expandafter\def\csname pold@decon.orig.4k.sft.gsm8k.sd\endcsname{0.00}
\expandafter\def\csname pold@decon.orig.4k.sft.he\endcsname{51.4}
\expandafter\def\csname pold@decon.orig.4k.sft.he.sd\endcsname{0.35}
\expandafter\def\csname pold@decon.orig.4k.sft.ife\endcsname{49.3}
\expandafter\def\csname pold@decon.orig.4k.sft.ife.sd\endcsname{0.27}
\expandafter\def\csname pold@decon.orig.4k.sft.jee\endcsname{3.0}
\expandafter\def\csname pold@decon.orig.4k.sft.jee.sd\endcsname{0.40}
\expandafter\def\csname pold@decon.orig.4k.sft.lcb\endcsname{7.0}
\expandafter\def\csname pold@decon.orig.4k.sft.lcb.sd\endcsname{0.31}
\expandafter\def\csname pold@decon.orig.4k.sft.m500\endcsname{19.7}
\expandafter\def\csname pold@decon.orig.4k.sft.m500.sd\endcsname{0.81}
\expandafter\def\csname pold@decon.orig.4k.sft.mbpp\endcsname{42.7}
\expandafter\def\csname pold@decon.orig.4k.sft.mbpp.sd\endcsname{0.12}
\expandafter\def\csname pold@mask.change.16k.dpo.a24\endcsname{\ensuremath{-3.3}}
\expandafter\def\csname pold@mask.change.16k.dpo.a25\endcsname{\ensuremath{-1.1}}
\expandafter\def\csname pold@mask.change.16k.dpo.amc\endcsname{\ensuremath{-2.5}}
\expandafter\def\csname pold@mask.change.16k.dpo.avg\endcsname{\ensuremath{+0.6}}
\expandafter\def\csname pold@mask.change.16k.dpo.gpqa\endcsname{\ensuremath{+3.5}}
\expandafter\def\csname pold@mask.change.16k.dpo.gsm8k\endcsname{\ensuremath{+5.2}}
\expandafter\def\csname pold@mask.change.16k.dpo.he\endcsname{\ensuremath{+2.0}}
\expandafter\def\csname pold@mask.change.16k.dpo.ife\endcsname{\ensuremath{+3.8}}
\expandafter\def\csname pold@mask.change.16k.dpo.jee\endcsname{\ensuremath{+0.6}}
\expandafter\def\csname pold@mask.change.16k.dpo.lcb\endcsname{\ensuremath{-1.3}}
\expandafter\def\csname pold@mask.change.16k.dpo.m500\endcsname{\ensuremath{-1.3}}
\expandafter\def\csname pold@mask.change.16k.dpo.mbpp\endcsname{\ensuremath{+0.9}}
\expandafter\def\csname pold@mask.change.16k.sft.a24\endcsname{\ensuremath{-3.3}}
\expandafter\def\csname pold@mask.change.16k.sft.a25\endcsname{\ensuremath{-3.3}}
\expandafter\def\csname pold@mask.change.16k.sft.amc\endcsname{\ensuremath{-5.0}}
\expandafter\def\csname pold@mask.change.16k.sft.avg\endcsname{\ensuremath{+0.4}}
\expandafter\def\csname pold@mask.change.16k.sft.gpqa\endcsname{\ensuremath{+2.4}}
\expandafter\def\csname pold@mask.change.16k.sft.gsm8k\endcsname{\ensuremath{+5.9}}
\expandafter\def\csname pold@mask.change.16k.sft.he\endcsname{\ensuremath{+2.6}}
\expandafter\def\csname pold@mask.change.16k.sft.ife\endcsname{\ensuremath{+3.6}}
\expandafter\def\csname pold@mask.change.16k.sft.jee\endcsname{\ensuremath{+2.1}}
\expandafter\def\csname pold@mask.change.16k.sft.lcb\endcsname{\ensuremath{-1.5}}
\expandafter\def\csname pold@mask.change.16k.sft.m500\endcsname{\ensuremath{+0.5}}
\expandafter\def\csname pold@mask.change.16k.sft.mbpp\endcsname{\ensuremath{+0.6}}
\expandafter\def\csname pold@mask.change.4k.dpo.a24\endcsname{\ensuremath{+0.0}}
\expandafter\def\csname pold@mask.change.4k.dpo.a25\endcsname{\ensuremath{-3.3}}
\expandafter\def\csname pold@mask.change.4k.dpo.amc\endcsname{\ensuremath{+0.8}}
\expandafter\def\csname pold@mask.change.4k.dpo.avg\endcsname{\ensuremath{+0.9}}
\expandafter\def\csname pold@mask.change.4k.dpo.gpqa\endcsname{\ensuremath{-0.5}}
\expandafter\def\csname pold@mask.change.4k.dpo.gsm8k\endcsname{\ensuremath{+2.5}}
\expandafter\def\csname pold@mask.change.4k.dpo.he\endcsname{\ensuremath{+5.7}}
\expandafter\def\csname pold@mask.change.4k.dpo.ife\endcsname{\ensuremath{+4.9}}
\expandafter\def\csname pold@mask.change.4k.dpo.jee\endcsname{\ensuremath{-0.4}}
\expandafter\def\csname pold@mask.change.4k.dpo.lcb\endcsname{\ensuremath{+1.8}}
\expandafter\def\csname pold@mask.change.4k.dpo.m500\endcsname{\ensuremath{-2.4}}
\expandafter\def\csname pold@mask.change.4k.dpo.mbpp\endcsname{\ensuremath{+0.9}}
\expandafter\def\csname pold@mask.change.4k.sft.a24\endcsname{\ensuremath{+0.0}}
\expandafter\def\csname pold@mask.change.4k.sft.a25\endcsname{\ensuremath{+0.0}}
\expandafter\def\csname pold@mask.change.4k.sft.amc\endcsname{\ensuremath{-1.7}}
\expandafter\def\csname pold@mask.change.4k.sft.avg\endcsname{\ensuremath{+1.4}}
\expandafter\def\csname pold@mask.change.4k.sft.gpqa\endcsname{\ensuremath{-1.2}}
\expandafter\def\csname pold@mask.change.4k.sft.gsm8k\endcsname{\ensuremath{+2.3}}
\expandafter\def\csname pold@mask.change.4k.sft.he\endcsname{\ensuremath{+9.3}}
\expandafter\def\csname pold@mask.change.4k.sft.ife\endcsname{\ensuremath{+3.7}}
\expandafter\def\csname pold@mask.change.4k.sft.jee\endcsname{\ensuremath{+1.2}}
\expandafter\def\csname pold@mask.change.4k.sft.lcb\endcsname{\ensuremath{+1.2}}
\expandafter\def\csname pold@mask.change.4k.sft.m500\endcsname{\ensuremath{-2.5}}
\expandafter\def\csname pold@mask.change.4k.sft.mbpp\endcsname{\ensuremath{+2.7}}
\expandafter\def\csname pold@mask.change.a24.max\endcsname{\ensuremath{+0.0}}
\expandafter\def\csname pold@mask.change.a24.min\endcsname{\ensuremath{-3.3}}
\expandafter\def\csname pold@mask.change.a25.max\endcsname{\ensuremath{+0.0}}
\expandafter\def\csname pold@mask.change.a25.min\endcsname{\ensuremath{-3.3}}
\expandafter\def\csname pold@mask.change.amc.max\endcsname{\ensuremath{+0.8}}
\expandafter\def\csname pold@mask.change.amc.min\endcsname{\ensuremath{-5.0}}
\expandafter\def\csname pold@mask.change.avg.max\endcsname{\ensuremath{+1.4}}
\expandafter\def\csname pold@mask.change.avg.min\endcsname{\ensuremath{+0.4}}
\expandafter\def\csname pold@mask.change.gpqa.max\endcsname{\ensuremath{+3.5}}
\expandafter\def\csname pold@mask.change.gpqa.min\endcsname{\ensuremath{-1.2}}
\expandafter\def\csname pold@mask.change.gsm8k.max\endcsname{\ensuremath{+5.9}}
\expandafter\def\csname pold@mask.change.gsm8k.min\endcsname{\ensuremath{+2.3}}
\expandafter\def\csname pold@mask.change.he.max\endcsname{\ensuremath{+9.3}}
\expandafter\def\csname pold@mask.change.he.min\endcsname{\ensuremath{+2.0}}
\expandafter\def\csname pold@mask.change.ife.max\endcsname{\ensuremath{+4.9}}
\expandafter\def\csname pold@mask.change.ife.min\endcsname{\ensuremath{+3.6}}
\expandafter\def\csname pold@mask.change.jee.max\endcsname{\ensuremath{+2.1}}
\expandafter\def\csname pold@mask.change.jee.min\endcsname{\ensuremath{-0.4}}
\expandafter\def\csname pold@mask.change.lcb.max\endcsname{\ensuremath{+1.8}}
\expandafter\def\csname pold@mask.change.lcb.min\endcsname{\ensuremath{-1.5}}
\expandafter\def\csname pold@mask.change.m500.max\endcsname{\ensuremath{+0.5}}
\expandafter\def\csname pold@mask.change.m500.min\endcsname{\ensuremath{-2.5}}
\expandafter\def\csname pold@mask.change.mbpp.max\endcsname{\ensuremath{+2.7}}
\expandafter\def\csname pold@mask.change.mbpp.min\endcsname{\ensuremath{+0.6}}
\expandafter\def\csname pold@mask.masked.16k.dpo.a24\endcsname{0.0}
\expandafter\def\csname pold@mask.masked.16k.dpo.a24.sd\endcsname{0.00}
\expandafter\def\csname pold@mask.masked.16k.dpo.a25\endcsname{0.0}
\expandafter\def\csname pold@mask.masked.16k.dpo.a25.sd\endcsname{0.00}
\expandafter\def\csname pold@mask.masked.16k.dpo.amc\endcsname{15.0}
\expandafter\def\csname pold@mask.masked.16k.dpo.amc.sd\endcsname{0.00}
\expandafter\def\csname pold@mask.masked.16k.dpo.avg\endcsname{27.5}
\expandafter\def\csname pold@mask.masked.16k.dpo.avg.sd\endcsname{0.15}
\expandafter\def\csname pold@mask.masked.16k.dpo.gpqa\endcsname{26.9}
\expandafter\def\csname pold@mask.masked.16k.dpo.gpqa.sd\endcsname{0.29}
\expandafter\def\csname pold@mask.masked.16k.dpo.gsm8k\endcsname{57.8}
\expandafter\def\csname pold@mask.masked.16k.dpo.gsm8k.sd\endcsname{0.00}
\expandafter\def\csname pold@mask.masked.16k.dpo.he\endcsname{54.7}
\expandafter\def\csname pold@mask.masked.16k.dpo.he.sd\endcsname{0.70}
\expandafter\def\csname pold@mask.masked.16k.dpo.ife\endcsname{56.4}
\expandafter\def\csname pold@mask.masked.16k.dpo.ife.sd\endcsname{1.03}
\expandafter\def\csname pold@mask.masked.16k.dpo.jee\endcsname{6.8}
\expandafter\def\csname pold@mask.masked.16k.dpo.jee.sd\endcsname{0.34}
\expandafter\def\csname pold@mask.masked.16k.dpo.lcb\endcsname{8.1}
\expandafter\def\csname pold@mask.masked.16k.dpo.lcb.sd\endcsname{0.27}
\expandafter\def\csname pold@mask.masked.16k.dpo.m500\endcsname{35.7}
\expandafter\def\csname pold@mask.masked.16k.dpo.m500.sd\endcsname{0.46}
\expandafter\def\csname pold@mask.masked.16k.dpo.mbpp\endcsname{41.3}
\expandafter\def\csname pold@mask.masked.16k.dpo.mbpp.sd\endcsname{0.31}
\expandafter\def\csname pold@mask.masked.16k.sft.a24\endcsname{0.0}
\expandafter\def\csname pold@mask.masked.16k.sft.a24.sd\endcsname{0.00}
\expandafter\def\csname pold@mask.masked.16k.sft.a25\endcsname{0.0}
\expandafter\def\csname pold@mask.masked.16k.sft.a25.sd\endcsname{0.00}
\expandafter\def\csname pold@mask.masked.16k.sft.amc\endcsname{10.0}
\expandafter\def\csname pold@mask.masked.16k.sft.amc.sd\endcsname{0.00}
\expandafter\def\csname pold@mask.masked.16k.sft.avg\endcsname{27.0}
\expandafter\def\csname pold@mask.masked.16k.sft.avg.sd\endcsname{0.09}
\expandafter\def\csname pold@mask.masked.16k.sft.gpqa\endcsname{25.8}
\expandafter\def\csname pold@mask.masked.16k.sft.gpqa.sd\endcsname{0.00}
\expandafter\def\csname pold@mask.masked.16k.sft.gsm8k\endcsname{57.5}
\expandafter\def\csname pold@mask.masked.16k.sft.gsm8k.sd\endcsname{0.00}
\expandafter\def\csname pold@mask.masked.16k.sft.he\endcsname{56.7}
\expandafter\def\csname pold@mask.masked.16k.sft.he.sd\endcsname{0.00}
\expandafter\def\csname pold@mask.masked.16k.sft.ife\endcsname{55.5}
\expandafter\def\csname pold@mask.masked.16k.sft.ife.sd\endcsname{0.26}
\expandafter\def\csname pold@mask.masked.16k.sft.jee\endcsname{7.2}
\expandafter\def\csname pold@mask.masked.16k.sft.jee.sd\endcsname{0.74}
\expandafter\def\csname pold@mask.masked.16k.sft.lcb\endcsname{8.1}
\expandafter\def\csname pold@mask.masked.16k.sft.lcb.sd\endcsname{0.27}
\expandafter\def\csname pold@mask.masked.16k.sft.m500\endcsname{35.5}
\expandafter\def\csname pold@mask.masked.16k.sft.m500.sd\endcsname{0.23}
\expandafter\def\csname pold@mask.masked.16k.sft.mbpp\endcsname{41.0}
\expandafter\def\csname pold@mask.masked.16k.sft.mbpp.sd\endcsname{0.40}
\expandafter\def\csname pold@mask.masked.4k.dpo.a24\endcsname{0.0}
\expandafter\def\csname pold@mask.masked.4k.dpo.a24.sd\endcsname{0.00}
\expandafter\def\csname pold@mask.masked.4k.dpo.a25\endcsname{0.0}
\expandafter\def\csname pold@mask.masked.4k.dpo.a25.sd\endcsname{0.00}
\expandafter\def\csname pold@mask.masked.4k.dpo.amc\endcsname{11.7}
\expandafter\def\csname pold@mask.masked.4k.dpo.amc.sd\endcsname{1.44}
\expandafter\def\csname pold@mask.masked.4k.dpo.avg\endcsname{24.5}
\expandafter\def\csname pold@mask.masked.4k.dpo.avg.sd\endcsname{0.20}
\expandafter\def\csname pold@mask.masked.4k.dpo.gpqa\endcsname{20.7}
\expandafter\def\csname pold@mask.masked.4k.dpo.gpqa.sd\endcsname{0.51}
\expandafter\def\csname pold@mask.masked.4k.dpo.gsm8k\endcsname{52.7}
\expandafter\def\csname pold@mask.masked.4k.dpo.gsm8k.sd\endcsname{0.00}
\expandafter\def\csname pold@mask.masked.4k.dpo.he\endcsname{53.0}
\expandafter\def\csname pold@mask.masked.4k.dpo.he.sd\endcsname{0.61}
\expandafter\def\csname pold@mask.masked.4k.dpo.ife\endcsname{54.6}
\expandafter\def\csname pold@mask.masked.4k.dpo.ife.sd\endcsname{0.00}
\expandafter\def\csname pold@mask.masked.4k.dpo.jee\endcsname{4.0}
\expandafter\def\csname pold@mask.masked.4k.dpo.jee.sd\endcsname{0.33}
\expandafter\def\csname pold@mask.masked.4k.dpo.lcb\endcsname{2.8}
\expandafter\def\csname pold@mask.masked.4k.dpo.lcb.sd\endcsname{0.41}
\expandafter\def\csname pold@mask.masked.4k.dpo.m500\endcsname{28.1}
\expandafter\def\csname pold@mask.masked.4k.dpo.m500.sd\endcsname{0.42}
\expandafter\def\csname pold@mask.masked.4k.dpo.mbpp\endcsname{42.1}
\expandafter\def\csname pold@mask.masked.4k.dpo.mbpp.sd\endcsname{0.31}
\expandafter\def\csname pold@mask.masked.4k.sft.a24\endcsname{0.0}
\expandafter\def\csname pold@mask.masked.4k.sft.a24.sd\endcsname{0.00}
\expandafter\def\csname pold@mask.masked.4k.sft.a25\endcsname{0.0}
\expandafter\def\csname pold@mask.masked.4k.sft.a25.sd\endcsname{0.00}
\expandafter\def\csname pold@mask.masked.4k.sft.amc\endcsname{10.8}
\expandafter\def\csname pold@mask.masked.4k.sft.amc.sd\endcsname{3.82}
\expandafter\def\csname pold@mask.masked.4k.sft.avg\endcsname{24.1}
\expandafter\def\csname pold@mask.masked.4k.sft.avg.sd\endcsname{0.36}
\expandafter\def\csname pold@mask.masked.4k.sft.gpqa\endcsname{19.5}
\expandafter\def\csname pold@mask.masked.4k.sft.gpqa.sd\endcsname{0.58}
\expandafter\def\csname pold@mask.masked.4k.sft.gsm8k\endcsname{52.2}
\expandafter\def\csname pold@mask.masked.4k.sft.gsm8k.sd\endcsname{0.00}
\expandafter\def\csname pold@mask.masked.4k.sft.he\endcsname{53.7}
\expandafter\def\csname pold@mask.masked.4k.sft.he.sd\endcsname{0.00}
\expandafter\def\csname pold@mask.masked.4k.sft.ife\endcsname{51.7}
\expandafter\def\csname pold@mask.masked.4k.sft.ife.sd\endcsname{0.08}
\expandafter\def\csname pold@mask.masked.4k.sft.jee\endcsname{5.0}
\expandafter\def\csname pold@mask.masked.4k.sft.jee.sd\endcsname{0.46}
\expandafter\def\csname pold@mask.masked.4k.sft.lcb\endcsname{2.3}
\expandafter\def\csname pold@mask.masked.4k.sft.lcb.sd\endcsname{0.41}
\expandafter\def\csname pold@mask.masked.4k.sft.m500\endcsname{27.0}
\expandafter\def\csname pold@mask.masked.4k.sft.m500.sd\endcsname{0.35}
\expandafter\def\csname pold@mask.masked.4k.sft.mbpp\endcsname{42.6}
\expandafter\def\csname pold@mask.masked.4k.sft.mbpp.sd\endcsname{0.00}
\expandafter\def\csname pold@mask.unmasked.16k.dpo.a24\endcsname{3.3}
\expandafter\def\csname pold@mask.unmasked.16k.dpo.a24.sd\endcsname{0.00}
\expandafter\def\csname pold@mask.unmasked.16k.dpo.a25\endcsname{1.1}
\expandafter\def\csname pold@mask.unmasked.16k.dpo.a25.sd\endcsname{1.92}
\expandafter\def\csname pold@mask.unmasked.16k.dpo.amc\endcsname{17.5}
\expandafter\def\csname pold@mask.unmasked.16k.dpo.amc.sd\endcsname{0.00}
\expandafter\def\csname pold@mask.unmasked.16k.dpo.avg\endcsname{26.9}
\expandafter\def\csname pold@mask.unmasked.16k.dpo.avg.sd\endcsname{0.04}
\expandafter\def\csname pold@mask.unmasked.16k.dpo.gpqa\endcsname{23.4}
\expandafter\def\csname pold@mask.unmasked.16k.dpo.gpqa.sd\endcsname{0.29}
\expandafter\def\csname pold@mask.unmasked.16k.dpo.gsm8k\endcsname{52.6}
\expandafter\def\csname pold@mask.unmasked.16k.dpo.gsm8k.sd\endcsname{0.00}
\expandafter\def\csname pold@mask.unmasked.16k.dpo.he\endcsname{52.6}
\expandafter\def\csname pold@mask.unmasked.16k.dpo.he.sd\endcsname{0.70}
\expandafter\def\csname pold@mask.unmasked.16k.dpo.ife\endcsname{52.6}
\expandafter\def\csname pold@mask.unmasked.16k.dpo.ife.sd\endcsname{0.60}
\expandafter\def\csname pold@mask.unmasked.16k.dpo.jee\endcsname{6.2}
\expandafter\def\csname pold@mask.unmasked.16k.dpo.jee.sd\endcsname{0.20}
\expandafter\def\csname pold@mask.unmasked.16k.dpo.lcb\endcsname{9.4}
\expandafter\def\csname pold@mask.unmasked.16k.dpo.lcb.sd\endcsname{0.31}
\expandafter\def\csname pold@mask.unmasked.16k.dpo.m500\endcsname{37.0}
\expandafter\def\csname pold@mask.unmasked.16k.dpo.m500.sd\endcsname{0.80}
\expandafter\def\csname pold@mask.unmasked.16k.dpo.mbpp\endcsname{40.3}
\expandafter\def\csname pold@mask.unmasked.16k.dpo.mbpp.sd\endcsname{0.12}
\expandafter\def\csname pold@mask.unmasked.16k.sft.a24\endcsname{3.3}
\expandafter\def\csname pold@mask.unmasked.16k.sft.a24.sd\endcsname{0.00}
\expandafter\def\csname pold@mask.unmasked.16k.sft.a25\endcsname{3.3}
\expandafter\def\csname pold@mask.unmasked.16k.sft.a25.sd\endcsname{0.00}
\expandafter\def\csname pold@mask.unmasked.16k.sft.amc\endcsname{15.0}
\expandafter\def\csname pold@mask.unmasked.16k.sft.amc.sd\endcsname{0.00}
\expandafter\def\csname pold@mask.unmasked.16k.sft.avg\endcsname{26.6}
\expandafter\def\csname pold@mask.unmasked.16k.sft.avg.sd\endcsname{0.11}
\expandafter\def\csname pold@mask.unmasked.16k.sft.gpqa\endcsname{23.4}
\expandafter\def\csname pold@mask.unmasked.16k.sft.gpqa.sd\endcsname{0.29}
\expandafter\def\csname pold@mask.unmasked.16k.sft.gsm8k\endcsname{51.6}
\expandafter\def\csname pold@mask.unmasked.16k.sft.gsm8k.sd\endcsname{0.00}
\expandafter\def\csname pold@mask.unmasked.16k.sft.he\endcsname{54.1}
\expandafter\def\csname pold@mask.unmasked.16k.sft.he.sd\endcsname{0.35}
\expandafter\def\csname pold@mask.unmasked.16k.sft.ife\endcsname{51.9}
\expandafter\def\csname pold@mask.unmasked.16k.sft.ife.sd\endcsname{0.46}
\expandafter\def\csname pold@mask.unmasked.16k.sft.jee\endcsname{5.1}
\expandafter\def\csname pold@mask.unmasked.16k.sft.jee.sd\endcsname{0.27}
\expandafter\def\csname pold@mask.unmasked.16k.sft.lcb\endcsname{9.7}
\expandafter\def\csname pold@mask.unmasked.16k.sft.lcb.sd\endcsname{0.16}
\expandafter\def\csname pold@mask.unmasked.16k.sft.m500\endcsname{35.0}
\expandafter\def\csname pold@mask.unmasked.16k.sft.m500.sd\endcsname{0.53}
\expandafter\def\csname pold@mask.unmasked.16k.sft.mbpp\endcsname{40.4}
\expandafter\def\csname pold@mask.unmasked.16k.sft.mbpp.sd\endcsname{0.35}
\expandafter\def\csname pold@mask.unmasked.4k.dpo.a24\endcsname{0.0}
\expandafter\def\csname pold@mask.unmasked.4k.dpo.a24.sd\endcsname{0.00}
\expandafter\def\csname pold@mask.unmasked.4k.dpo.a25\endcsname{3.3}
\expandafter\def\csname pold@mask.unmasked.4k.dpo.a25.sd\endcsname{0.00}
\expandafter\def\csname pold@mask.unmasked.4k.dpo.amc\endcsname{10.8}
\expandafter\def\csname pold@mask.unmasked.4k.dpo.amc.sd\endcsname{1.44}
\expandafter\def\csname pold@mask.unmasked.4k.dpo.avg\endcsname{23.6}
\expandafter\def\csname pold@mask.unmasked.4k.dpo.avg.sd\endcsname{0.17}
\expandafter\def\csname pold@mask.unmasked.4k.dpo.gpqa\endcsname{21.2}
\expandafter\def\csname pold@mask.unmasked.4k.dpo.gpqa.sd\endcsname{0.00}
\expandafter\def\csname pold@mask.unmasked.4k.dpo.gsm8k\endcsname{50.2}
\expandafter\def\csname pold@mask.unmasked.4k.dpo.gsm8k.sd\endcsname{0.00}
\expandafter\def\csname pold@mask.unmasked.4k.dpo.he\endcsname{47.4}
\expandafter\def\csname pold@mask.unmasked.4k.dpo.he.sd\endcsname{0.35}
\expandafter\def\csname pold@mask.unmasked.4k.dpo.ife\endcsname{49.8}
\expandafter\def\csname pold@mask.unmasked.4k.dpo.ife.sd\endcsname{0.08}
\expandafter\def\csname pold@mask.unmasked.4k.dpo.jee\endcsname{4.5}
\expandafter\def\csname pold@mask.unmasked.4k.dpo.jee.sd\endcsname{0.34}
\expandafter\def\csname pold@mask.unmasked.4k.dpo.lcb\endcsname{1.0}
\expandafter\def\csname pold@mask.unmasked.4k.dpo.lcb.sd\endcsname{0.16}
\expandafter\def\csname pold@mask.unmasked.4k.dpo.m500\endcsname{30.5}
\expandafter\def\csname pold@mask.unmasked.4k.dpo.m500.sd\endcsname{0.12}
\expandafter\def\csname pold@mask.unmasked.4k.dpo.mbpp\endcsname{41.2}
\expandafter\def\csname pold@mask.unmasked.4k.dpo.mbpp.sd\endcsname{0.20}
\expandafter\def\csname pold@mask.unmasked.4k.sft.a24\endcsname{0.0}
\expandafter\def\csname pold@mask.unmasked.4k.sft.a24.sd\endcsname{0.00}
\expandafter\def\csname pold@mask.unmasked.4k.sft.a25\endcsname{0.0}
\expandafter\def\csname pold@mask.unmasked.4k.sft.a25.sd\endcsname{0.00}
\expandafter\def\csname pold@mask.unmasked.4k.sft.amc\endcsname{12.5}
\expandafter\def\csname pold@mask.unmasked.4k.sft.amc.sd\endcsname{0.00}
\expandafter\def\csname pold@mask.unmasked.4k.sft.avg\endcsname{22.7}
\expandafter\def\csname pold@mask.unmasked.4k.sft.avg.sd\endcsname{0.14}
\expandafter\def\csname pold@mask.unmasked.4k.sft.gpqa\endcsname{20.7}
\expandafter\def\csname pold@mask.unmasked.4k.sft.gpqa.sd\endcsname{0.87}
\expandafter\def\csname pold@mask.unmasked.4k.sft.gsm8k\endcsname{49.9}
\expandafter\def\csname pold@mask.unmasked.4k.sft.gsm8k.sd\endcsname{0.00}
\expandafter\def\csname pold@mask.unmasked.4k.sft.he\endcsname{44.3}
\expandafter\def\csname pold@mask.unmasked.4k.sft.he.sd\endcsname{0.70}
\expandafter\def\csname pold@mask.unmasked.4k.sft.ife\endcsname{48.0}
\expandafter\def\csname pold@mask.unmasked.4k.sft.ife.sd\endcsname{0.08}
\expandafter\def\csname pold@mask.unmasked.4k.sft.jee\endcsname{3.7}
\expandafter\def\csname pold@mask.unmasked.4k.sft.jee.sd\endcsname{0.55}
\expandafter\def\csname pold@mask.unmasked.4k.sft.lcb\endcsname{1.2}
\expandafter\def\csname pold@mask.unmasked.4k.sft.lcb.sd\endcsname{0.16}
\expandafter\def\csname pold@mask.unmasked.4k.sft.m500\endcsname{29.5}
\expandafter\def\csname pold@mask.unmasked.4k.sft.m500.sd\endcsname{0.23}
\expandafter\def\csname pold@mask.unmasked.4k.sft.mbpp\endcsname{39.9}
\expandafter\def\csname pold@mask.unmasked.4k.sft.mbpp.sd\endcsname{0.23}
\expandafter\def\csname pold@small.bag.16k.a24.max\endcsname{0.0}
\expandafter\def\csname pold@small.bag.16k.a24.min\endcsname{0.0}
\expandafter\def\csname pold@small.bag.16k.a25.max\endcsname{0.0}
\expandafter\def\csname pold@small.bag.16k.a25.min\endcsname{0.0}
\expandafter\def\csname pold@small.bag.16k.amc.max\endcsname{5.0}
\expandafter\def\csname pold@small.bag.16k.amc.min\endcsname{0.0}
\expandafter\def\csname pold@small.bag.16k.avg.max\endcsname{7.7}
\expandafter\def\csname pold@small.bag.16k.avg.min\endcsname{6.5}
\expandafter\def\csname pold@small.bag.16k.base.a24\endcsname{0.0}
\expandafter\def\csname pold@small.bag.16k.base.a24.sd\endcsname{0.00}
\expandafter\def\csname pold@small.bag.16k.base.a25\endcsname{0.0}
\expandafter\def\csname pold@small.bag.16k.base.a25.sd\endcsname{0.00}
\expandafter\def\csname pold@small.bag.16k.base.amc\endcsname{0.0}
\expandafter\def\csname pold@small.bag.16k.base.amc.sd\endcsname{0.00}
\expandafter\def\csname pold@small.bag.16k.base.avg\endcsname{6.5}
\expandafter\def\csname pold@small.bag.16k.base.avg.sd\endcsname{0.06}
\expandafter\def\csname pold@small.bag.16k.base.gpqa\endcsname{21.0}
\expandafter\def\csname pold@small.bag.16k.base.gpqa.sd\endcsname{0.29}
\expandafter\def\csname pold@small.bag.16k.base.gsm8k\endcsname{5.4}
\expandafter\def\csname pold@small.bag.16k.base.gsm8k.sd\endcsname{0.00}
\expandafter\def\csname pold@small.bag.16k.base.he\endcsname{1.2}
\expandafter\def\csname pold@small.bag.16k.base.he.sd\endcsname{0.00}
\expandafter\def\csname pold@small.bag.16k.base.ife\endcsname{40.4}
\expandafter\def\csname pold@small.bag.16k.base.ife.sd\endcsname{0.53}
\expandafter\def\csname pold@small.bag.16k.base.jee\endcsname{1.8}
\expandafter\def\csname pold@small.bag.16k.base.jee.sd\endcsname{0.22}
\expandafter\def\csname pold@small.bag.16k.base.lcb\endcsname{0.0}
\expandafter\def\csname pold@small.bag.16k.base.lcb.sd\endcsname{0.00}
\expandafter\def\csname pold@small.bag.16k.base.m500\endcsname{1.8}
\expandafter\def\csname pold@small.bag.16k.base.m500.sd\endcsname{0.20}
\expandafter\def\csname pold@small.bag.16k.base.mbpp\endcsname{0.0}
\expandafter\def\csname pold@small.bag.16k.base.mbpp.sd\endcsname{0.00}
\expandafter\def\csname pold@small.bag.16k.dpo.a24\endcsname{0.0}
\expandafter\def\csname pold@small.bag.16k.dpo.a24.sd\endcsname{0.00}
\expandafter\def\csname pold@small.bag.16k.dpo.a25\endcsname{0.0}
\expandafter\def\csname pold@small.bag.16k.dpo.a25.sd\endcsname{0.00}
\expandafter\def\csname pold@small.bag.16k.dpo.amc\endcsname{2.5}
\expandafter\def\csname pold@small.bag.16k.dpo.amc.sd\endcsname{0.00}
\expandafter\def\csname pold@small.bag.16k.dpo.avg\endcsname{7.5}
\expandafter\def\csname pold@small.bag.16k.dpo.avg.sd\endcsname{0.04}
\expandafter\def\csname pold@small.bag.16k.dpo.gpqa\endcsname{29.8}
\expandafter\def\csname pold@small.bag.16k.dpo.gpqa.sd\endcsname{0.00}
\expandafter\def\csname pold@small.bag.16k.dpo.gsm8k\endcsname{8.3}
\expandafter\def\csname pold@small.bag.16k.dpo.gsm8k.sd\endcsname{0.00}
\expandafter\def\csname pold@small.bag.16k.dpo.he\endcsname{0.0}
\expandafter\def\csname pold@small.bag.16k.dpo.he.sd\endcsname{0.00}
\expandafter\def\csname pold@small.bag.16k.dpo.ife\endcsname{37.5}
\expandafter\def\csname pold@small.bag.16k.dpo.ife.sd\endcsname{0.40}
\expandafter\def\csname pold@small.bag.16k.dpo.jee\endcsname{1.9}
\expandafter\def\csname pold@small.bag.16k.dpo.jee.sd\endcsname{0.25}
\expandafter\def\csname pold@small.bag.16k.dpo.lcb\endcsname{0.0}
\expandafter\def\csname pold@small.bag.16k.dpo.lcb.sd\endcsname{0.00}
\expandafter\def\csname pold@small.bag.16k.dpo.m500\endcsname{2.9}
\expandafter\def\csname pold@small.bag.16k.dpo.m500.sd\endcsname{0.23}
\expandafter\def\csname pold@small.bag.16k.dpo.mbpp\endcsname{0.0}
\expandafter\def\csname pold@small.bag.16k.dpo.mbpp.sd\endcsname{0.00}
\expandafter\def\csname pold@small.bag.16k.gpqa.max\endcsname{30.3}
\expandafter\def\csname pold@small.bag.16k.gpqa.min\endcsname{21.0}
\expandafter\def\csname pold@small.bag.16k.gsm8k.max\endcsname{8.3}
\expandafter\def\csname pold@small.bag.16k.gsm8k.min\endcsname{5.4}
\expandafter\def\csname pold@small.bag.16k.he.max\endcsname{1.2}
\expandafter\def\csname pold@small.bag.16k.he.min\endcsname{0.0}
\expandafter\def\csname pold@small.bag.16k.ife.max\endcsname{40.4}
\expandafter\def\csname pold@small.bag.16k.ife.min\endcsname{37.3}
\expandafter\def\csname pold@small.bag.16k.jee.max\endcsname{1.9}
\expandafter\def\csname pold@small.bag.16k.jee.min\endcsname{1.4}
\expandafter\def\csname pold@small.bag.16k.lcb.max\endcsname{0.0}
\expandafter\def\csname pold@small.bag.16k.lcb.min\endcsname{0.0}
\expandafter\def\csname pold@small.bag.16k.m500.max\endcsname{2.9}
\expandafter\def\csname pold@small.bag.16k.m500.min\endcsname{1.8}
\expandafter\def\csname pold@small.bag.16k.mbpp.max\endcsname{0.2}
\expandafter\def\csname pold@small.bag.16k.mbpp.min\endcsname{0.0}
\expandafter\def\csname pold@small.bag.16k.post.a24.max\endcsname{0.0}
\expandafter\def\csname pold@small.bag.16k.post.a24.min\endcsname{0.0}
\expandafter\def\csname pold@small.bag.16k.post.a25.max\endcsname{0.0}
\expandafter\def\csname pold@small.bag.16k.post.a25.min\endcsname{0.0}
\expandafter\def\csname pold@small.bag.16k.post.amc.max\endcsname{5.0}
\expandafter\def\csname pold@small.bag.16k.post.amc.min\endcsname{2.5}
\expandafter\def\csname pold@small.bag.16k.post.avg.max\endcsname{7.7}
\expandafter\def\csname pold@small.bag.16k.post.avg.min\endcsname{7.5}
\expandafter\def\csname pold@small.bag.16k.post.gpqa.max\endcsname{30.3}
\expandafter\def\csname pold@small.bag.16k.post.gpqa.min\endcsname{29.8}
\expandafter\def\csname pold@small.bag.16k.post.gsm8k.max\endcsname{8.3}
\expandafter\def\csname pold@small.bag.16k.post.gsm8k.min\endcsname{8.3}
\expandafter\def\csname pold@small.bag.16k.post.he.max\endcsname{0.0}
\expandafter\def\csname pold@small.bag.16k.post.he.min\endcsname{0.0}
\expandafter\def\csname pold@small.bag.16k.post.ife.max\endcsname{37.5}
\expandafter\def\csname pold@small.bag.16k.post.ife.min\endcsname{37.3}
\expandafter\def\csname pold@small.bag.16k.post.jee.max\endcsname{1.9}
\expandafter\def\csname pold@small.bag.16k.post.jee.min\endcsname{1.4}
\expandafter\def\csname pold@small.bag.16k.post.lcb.max\endcsname{0.0}
\expandafter\def\csname pold@small.bag.16k.post.lcb.min\endcsname{0.0}
\expandafter\def\csname pold@small.bag.16k.post.m500.max\endcsname{2.9}
\expandafter\def\csname pold@small.bag.16k.post.m500.min\endcsname{2.0}
\expandafter\def\csname pold@small.bag.16k.post.mbpp.max\endcsname{0.2}
\expandafter\def\csname pold@small.bag.16k.post.mbpp.min\endcsname{0.0}
\expandafter\def\csname pold@small.bag.16k.sft.a24\endcsname{0.0}
\expandafter\def\csname pold@small.bag.16k.sft.a24.sd\endcsname{0.00}
\expandafter\def\csname pold@small.bag.16k.sft.a25\endcsname{0.0}
\expandafter\def\csname pold@small.bag.16k.sft.a25.sd\endcsname{0.00}
\expandafter\def\csname pold@small.bag.16k.sft.amc\endcsname{5.0}
\expandafter\def\csname pold@small.bag.16k.sft.amc.sd\endcsname{0.00}
\expandafter\def\csname pold@small.bag.16k.sft.avg\endcsname{7.7}
\expandafter\def\csname pold@small.bag.16k.sft.avg.sd\endcsname{0.06}
\expandafter\def\csname pold@small.bag.16k.sft.gpqa\endcsname{30.3}
\expandafter\def\csname pold@small.bag.16k.sft.gpqa.sd\endcsname{0.00}
\expandafter\def\csname pold@small.bag.16k.sft.gsm8k\endcsname{8.3}
\expandafter\def\csname pold@small.bag.16k.sft.gsm8k.sd\endcsname{0.00}
\expandafter\def\csname pold@small.bag.16k.sft.he\endcsname{0.0}
\expandafter\def\csname pold@small.bag.16k.sft.he.sd\endcsname{0.00}
\expandafter\def\csname pold@small.bag.16k.sft.ife\endcsname{37.3}
\expandafter\def\csname pold@small.bag.16k.sft.ife.sd\endcsname{0.33}
\expandafter\def\csname pold@small.bag.16k.sft.jee\endcsname{1.4}
\expandafter\def\csname pold@small.bag.16k.sft.jee.sd\endcsname{0.41}
\expandafter\def\csname pold@small.bag.16k.sft.lcb\endcsname{0.0}
\expandafter\def\csname pold@small.bag.16k.sft.lcb.sd\endcsname{0.00}
\expandafter\def\csname pold@small.bag.16k.sft.m500\endcsname{2.0}
\expandafter\def\csname pold@small.bag.16k.sft.m500.sd\endcsname{0.20}
\expandafter\def\csname pold@small.bag.16k.sft.mbpp\endcsname{0.2}
\expandafter\def\csname pold@small.bag.16k.sft.mbpp.sd\endcsname{0.00}
\expandafter\def\csname pold@small.bag.4k.a24.max\endcsname{0.0}
\expandafter\def\csname pold@small.bag.4k.a24.min\endcsname{0.0}
\expandafter\def\csname pold@small.bag.4k.a25.max\endcsname{0.0}
\expandafter\def\csname pold@small.bag.4k.a25.min\endcsname{0.0}
\expandafter\def\csname pold@small.bag.4k.amc.max\endcsname{3.3}
\expandafter\def\csname pold@small.bag.4k.amc.min\endcsname{0.0}
\expandafter\def\csname pold@small.bag.4k.avg.max\endcsname{7.0}
\expandafter\def\csname pold@small.bag.4k.avg.min\endcsname{5.3}
\expandafter\def\csname pold@small.bag.4k.base.a24\endcsname{0.0}
\expandafter\def\csname pold@small.bag.4k.base.a24.sd\endcsname{0.00}
\expandafter\def\csname pold@small.bag.4k.base.a25\endcsname{0.0}
\expandafter\def\csname pold@small.bag.4k.base.a25.sd\endcsname{0.00}
\expandafter\def\csname pold@small.bag.4k.base.amc\endcsname{0.0}
\expandafter\def\csname pold@small.bag.4k.base.amc.sd\endcsname{0.00}
\expandafter\def\csname pold@small.bag.4k.base.avg\endcsname{5.3}
\expandafter\def\csname pold@small.bag.4k.base.avg.sd\endcsname{0.12}
\expandafter\def\csname pold@small.bag.4k.base.gpqa\endcsname{21.9}
\expandafter\def\csname pold@small.bag.4k.base.gpqa.sd\endcsname{2.10}
\expandafter\def\csname pold@small.bag.4k.base.gsm8k\endcsname{2.4}
\expandafter\def\csname pold@small.bag.4k.base.gsm8k.sd\endcsname{0.00}
\expandafter\def\csname pold@small.bag.4k.base.he\endcsname{0.0}
\expandafter\def\csname pold@small.bag.4k.base.he.sd\endcsname{0.00}
\expandafter\def\csname pold@small.bag.4k.base.ife\endcsname{33.7}
\expandafter\def\csname pold@small.bag.4k.base.ife.sd\endcsname{0.60}
\expandafter\def\csname pold@small.bag.4k.base.jee\endcsname{0.2}
\expandafter\def\csname pold@small.bag.4k.base.jee.sd\endcsname{0.00}
\expandafter\def\csname pold@small.bag.4k.base.lcb\endcsname{0.0}
\expandafter\def\csname pold@small.bag.4k.base.lcb.sd\endcsname{0.00}
\expandafter\def\csname pold@small.bag.4k.base.m500\endcsname{0.5}
\expandafter\def\csname pold@small.bag.4k.base.m500.sd\endcsname{0.31}
\expandafter\def\csname pold@small.bag.4k.base.mbpp\endcsname{0.0}
\expandafter\def\csname pold@small.bag.4k.base.mbpp.sd\endcsname{0.00}
\expandafter\def\csname pold@small.bag.4k.dpo.a24\endcsname{0.0}
\expandafter\def\csname pold@small.bag.4k.dpo.a24.sd\endcsname{0.00}
\expandafter\def\csname pold@small.bag.4k.dpo.a25\endcsname{0.0}
\expandafter\def\csname pold@small.bag.4k.dpo.a25.sd\endcsname{0.00}
\expandafter\def\csname pold@small.bag.4k.dpo.amc\endcsname{3.3}
\expandafter\def\csname pold@small.bag.4k.dpo.amc.sd\endcsname{1.44}
\expandafter\def\csname pold@small.bag.4k.dpo.avg\endcsname{7.0}
\expandafter\def\csname pold@small.bag.4k.dpo.avg.sd\endcsname{0.12}
\expandafter\def\csname pold@small.bag.4k.dpo.gpqa\endcsname{25.3}
\expandafter\def\csname pold@small.bag.4k.dpo.gpqa.sd\endcsname{0.00}
\expandafter\def\csname pold@small.bag.4k.dpo.gsm8k\endcsname{7.7}
\expandafter\def\csname pold@small.bag.4k.dpo.gsm8k.sd\endcsname{0.00}
\expandafter\def\csname pold@small.bag.4k.dpo.he\endcsname{0.0}
\expandafter\def\csname pold@small.bag.4k.dpo.he.sd\endcsname{0.00}
\expandafter\def\csname pold@small.bag.4k.dpo.ife\endcsname{36.8}
\expandafter\def\csname pold@small.bag.4k.dpo.ife.sd\endcsname{0.30}
\expandafter\def\csname pold@small.bag.4k.dpo.jee\endcsname{1.6}
\expandafter\def\csname pold@small.bag.4k.dpo.jee.sd\endcsname{0.15}
\expandafter\def\csname pold@small.bag.4k.dpo.lcb\endcsname{0.0}
\expandafter\def\csname pold@small.bag.4k.dpo.lcb.sd\endcsname{0.00}
\expandafter\def\csname pold@small.bag.4k.dpo.m500\endcsname{2.8}
\expandafter\def\csname pold@small.bag.4k.dpo.m500.sd\endcsname{0.20}
\expandafter\def\csname pold@small.bag.4k.dpo.mbpp\endcsname{0.0}
\expandafter\def\csname pold@small.bag.4k.dpo.mbpp.sd\endcsname{0.00}
\expandafter\def\csname pold@small.bag.4k.gpqa.max\endcsname{26.3}
\expandafter\def\csname pold@small.bag.4k.gpqa.min\endcsname{21.9}
\expandafter\def\csname pold@small.bag.4k.gsm8k.max\endcsname{8.0}
\expandafter\def\csname pold@small.bag.4k.gsm8k.min\endcsname{2.4}
\expandafter\def\csname pold@small.bag.4k.he.max\endcsname{0.0}
\expandafter\def\csname pold@small.bag.4k.he.min\endcsname{0.0}
\expandafter\def\csname pold@small.bag.4k.ife.max\endcsname{36.8}
\expandafter\def\csname pold@small.bag.4k.ife.min\endcsname{33.7}
\expandafter\def\csname pold@small.bag.4k.jee.max\endcsname{1.7}
\expandafter\def\csname pold@small.bag.4k.jee.min\endcsname{0.2}
\expandafter\def\csname pold@small.bag.4k.lcb.max\endcsname{0.0}
\expandafter\def\csname pold@small.bag.4k.lcb.min\endcsname{0.0}
\expandafter\def\csname pold@small.bag.4k.m500.max\endcsname{2.8}
\expandafter\def\csname pold@small.bag.4k.m500.min\endcsname{0.5}
\expandafter\def\csname pold@small.bag.4k.mbpp.max\endcsname{0.0}
\expandafter\def\csname pold@small.bag.4k.mbpp.min\endcsname{0.0}
\expandafter\def\csname pold@small.bag.4k.post.a24.max\endcsname{0.0}
\expandafter\def\csname pold@small.bag.4k.post.a24.min\endcsname{0.0}
\expandafter\def\csname pold@small.bag.4k.post.a25.max\endcsname{0.0}
\expandafter\def\csname pold@small.bag.4k.post.a25.min\endcsname{0.0}
\expandafter\def\csname pold@small.bag.4k.post.amc.max\endcsname{3.3}
\expandafter\def\csname pold@small.bag.4k.post.amc.min\endcsname{0.0}
\expandafter\def\csname pold@small.bag.4k.post.avg.max\endcsname{7.0}
\expandafter\def\csname pold@small.bag.4k.post.avg.min\endcsname{6.8}
\expandafter\def\csname pold@small.bag.4k.post.gpqa.max\endcsname{26.3}
\expandafter\def\csname pold@small.bag.4k.post.gpqa.min\endcsname{25.3}
\expandafter\def\csname pold@small.bag.4k.post.gsm8k.max\endcsname{8.0}
\expandafter\def\csname pold@small.bag.4k.post.gsm8k.min\endcsname{7.7}
\expandafter\def\csname pold@small.bag.4k.post.he.max\endcsname{0.0}
\expandafter\def\csname pold@small.bag.4k.post.he.min\endcsname{0.0}
\expandafter\def\csname pold@small.bag.4k.post.ife.max\endcsname{36.8}
\expandafter\def\csname pold@small.bag.4k.post.ife.min\endcsname{36.2}
\expandafter\def\csname pold@small.bag.4k.post.jee.max\endcsname{1.7}
\expandafter\def\csname pold@small.bag.4k.post.jee.min\endcsname{1.6}
\expandafter\def\csname pold@small.bag.4k.post.lcb.max\endcsname{0.0}
\expandafter\def\csname pold@small.bag.4k.post.lcb.min\endcsname{0.0}
\expandafter\def\csname pold@small.bag.4k.post.m500.max\endcsname{2.8}
\expandafter\def\csname pold@small.bag.4k.post.m500.min\endcsname{2.1}
\expandafter\def\csname pold@small.bag.4k.post.mbpp.max\endcsname{0.0}
\expandafter\def\csname pold@small.bag.4k.post.mbpp.min\endcsname{0.0}
\expandafter\def\csname pold@small.bag.4k.sft.a24\endcsname{0.0}
\expandafter\def\csname pold@small.bag.4k.sft.a24.sd\endcsname{0.00}
\expandafter\def\csname pold@small.bag.4k.sft.a25\endcsname{0.0}
\expandafter\def\csname pold@small.bag.4k.sft.a25.sd\endcsname{0.00}
\expandafter\def\csname pold@small.bag.4k.sft.amc\endcsname{0.0}
\expandafter\def\csname pold@small.bag.4k.sft.amc.sd\endcsname{0.00}
\expandafter\def\csname pold@small.bag.4k.sft.avg\endcsname{6.8}
\expandafter\def\csname pold@small.bag.4k.sft.avg.sd\endcsname{0.02}
\expandafter\def\csname pold@small.bag.4k.sft.gpqa\endcsname{26.3}
\expandafter\def\csname pold@small.bag.4k.sft.gpqa.sd\endcsname{0.00}
\expandafter\def\csname pold@small.bag.4k.sft.gsm8k\endcsname{8.0}
\expandafter\def\csname pold@small.bag.4k.sft.gsm8k.sd\endcsname{0.00}
\expandafter\def\csname pold@small.bag.4k.sft.he\endcsname{0.0}
\expandafter\def\csname pold@small.bag.4k.sft.he.sd\endcsname{0.00}
\expandafter\def\csname pold@small.bag.4k.sft.ife\endcsname{36.2}
\expandafter\def\csname pold@small.bag.4k.sft.ife.sd\endcsname{0.27}
\expandafter\def\csname pold@small.bag.4k.sft.jee\endcsname{1.7}
\expandafter\def\csname pold@small.bag.4k.sft.jee.sd\endcsname{0.06}
\expandafter\def\csname pold@small.bag.4k.sft.lcb\endcsname{0.0}
\expandafter\def\csname pold@small.bag.4k.sft.lcb.sd\endcsname{0.00}
\expandafter\def\csname pold@small.bag.4k.sft.m500\endcsname{2.1}
\expandafter\def\csname pold@small.bag.4k.sft.m500.sd\endcsname{0.23}
\expandafter\def\csname pold@small.bag.4k.sft.mbpp\endcsname{0.0}
\expandafter\def\csname pold@small.bag.4k.sft.mbpp.sd\endcsname{0.00}
\expandafter\def\csname pold@small.bag.a24.max\endcsname{0.0}
\expandafter\def\csname pold@small.bag.a24.min\endcsname{0.0}
\expandafter\def\csname pold@small.bag.a25.max\endcsname{0.0}
\expandafter\def\csname pold@small.bag.a25.min\endcsname{0.0}
\expandafter\def\csname pold@small.bag.amc.max\endcsname{5.0}
\expandafter\def\csname pold@small.bag.amc.min\endcsname{0.0}
\expandafter\def\csname pold@small.bag.avg.max\endcsname{7.7}
\expandafter\def\csname pold@small.bag.avg.min\endcsname{5.3}
\expandafter\def\csname pold@small.bag.gpqa.max\endcsname{30.3}
\expandafter\def\csname pold@small.bag.gpqa.min\endcsname{21.0}
\expandafter\def\csname pold@small.bag.gsm8k.max\endcsname{8.3}
\expandafter\def\csname pold@small.bag.gsm8k.min\endcsname{2.4}
\expandafter\def\csname pold@small.bag.he.max\endcsname{1.2}
\expandafter\def\csname pold@small.bag.he.min\endcsname{0.0}
\expandafter\def\csname pold@small.bag.ife.max\endcsname{40.4}
\expandafter\def\csname pold@small.bag.ife.min\endcsname{33.7}
\expandafter\def\csname pold@small.bag.jee.max\endcsname{1.9}
\expandafter\def\csname pold@small.bag.jee.min\endcsname{0.2}
\expandafter\def\csname pold@small.bag.lcb.max\endcsname{0.0}
\expandafter\def\csname pold@small.bag.lcb.min\endcsname{0.0}
\expandafter\def\csname pold@small.bag.m500.max\endcsname{2.9}
\expandafter\def\csname pold@small.bag.m500.min\endcsname{0.5}
\expandafter\def\csname pold@small.bag.mbpp.max\endcsname{0.2}
\expandafter\def\csname pold@small.bag.mbpp.min\endcsname{0.0}
\expandafter\def\csname pold@small.bag.post.a24.max\endcsname{0.0}
\expandafter\def\csname pold@small.bag.post.a24.min\endcsname{0.0}
\expandafter\def\csname pold@small.bag.post.a25.max\endcsname{0.0}
\expandafter\def\csname pold@small.bag.post.a25.min\endcsname{0.0}
\expandafter\def\csname pold@small.bag.post.amc.max\endcsname{5.0}
\expandafter\def\csname pold@small.bag.post.amc.min\endcsname{0.0}
\expandafter\def\csname pold@small.bag.post.avg.max\endcsname{7.7}
\expandafter\def\csname pold@small.bag.post.avg.min\endcsname{6.8}
\expandafter\def\csname pold@small.bag.post.gpqa.max\endcsname{30.3}
\expandafter\def\csname pold@small.bag.post.gpqa.min\endcsname{25.3}
\expandafter\def\csname pold@small.bag.post.gsm8k.max\endcsname{8.3}
\expandafter\def\csname pold@small.bag.post.gsm8k.min\endcsname{7.7}
\expandafter\def\csname pold@small.bag.post.he.max\endcsname{0.0}
\expandafter\def\csname pold@small.bag.post.he.min\endcsname{0.0}
\expandafter\def\csname pold@small.bag.post.ife.max\endcsname{37.5}
\expandafter\def\csname pold@small.bag.post.ife.min\endcsname{36.2}
\expandafter\def\csname pold@small.bag.post.jee.max\endcsname{1.9}
\expandafter\def\csname pold@small.bag.post.jee.min\endcsname{1.4}
\expandafter\def\csname pold@small.bag.post.lcb.max\endcsname{0.0}
\expandafter\def\csname pold@small.bag.post.lcb.min\endcsname{0.0}
\expandafter\def\csname pold@small.bag.post.m500.max\endcsname{2.9}
\expandafter\def\csname pold@small.bag.post.m500.min\endcsname{2.0}
\expandafter\def\csname pold@small.bag.post.mbpp.max\endcsname{0.2}
\expandafter\def\csname pold@small.bag.post.mbpp.min\endcsname{0.0}
\expandafter\def\csname pold@small.mv04.16k.a24.max\endcsname{0.0}
\expandafter\def\csname pold@small.mv04.16k.a24.min\endcsname{0.0}
\expandafter\def\csname pold@small.mv04.16k.a25.max\endcsname{0.0}
\expandafter\def\csname pold@small.mv04.16k.a25.min\endcsname{0.0}
\expandafter\def\csname pold@small.mv04.16k.amc.max\endcsname{8.3}
\expandafter\def\csname pold@small.mv04.16k.amc.min\endcsname{2.5}
\expandafter\def\csname pold@small.mv04.16k.avg.max\endcsname{15.4}
\expandafter\def\csname pold@small.mv04.16k.avg.min\endcsname{13.7}
\expandafter\def\csname pold@small.mv04.16k.base.a24\endcsname{0.0}
\expandafter\def\csname pold@small.mv04.16k.base.a24.sd\endcsname{0.00}
\expandafter\def\csname pold@small.mv04.16k.base.a25\endcsname{0.0}
\expandafter\def\csname pold@small.mv04.16k.base.a25.sd\endcsname{0.00}
\expandafter\def\csname pold@small.mv04.16k.base.amc\endcsname{8.3}
\expandafter\def\csname pold@small.mv04.16k.base.amc.sd\endcsname{1.44}
\expandafter\def\csname pold@small.mv04.16k.base.avg\endcsname{15.4}
\expandafter\def\csname pold@small.mv04.16k.base.avg.sd\endcsname{0.07}
\expandafter\def\csname pold@small.mv04.16k.base.gpqa\endcsname{25.8}
\expandafter\def\csname pold@small.mv04.16k.base.gpqa.sd\endcsname{0.00}
\expandafter\def\csname pold@small.mv04.16k.base.gsm8k\endcsname{29.4}
\expandafter\def\csname pold@small.mv04.16k.base.gsm8k.sd\endcsname{0.00}
\expandafter\def\csname pold@small.mv04.16k.base.he\endcsname{23.2}
\expandafter\def\csname pold@small.mv04.16k.base.he.sd\endcsname{0.00}
\expandafter\def\csname pold@small.mv04.16k.base.ife\endcsname{35.2}
\expandafter\def\csname pold@small.mv04.16k.base.ife.sd\endcsname{0.00}
\expandafter\def\csname pold@small.mv04.16k.base.jee\endcsname{4.1}
\expandafter\def\csname pold@small.mv04.16k.base.jee.sd\endcsname{0.82}
\expandafter\def\csname pold@small.mv04.16k.base.lcb\endcsname{1.1}
\expandafter\def\csname pold@small.mv04.16k.base.lcb.sd\endcsname{0.00}
\expandafter\def\csname pold@small.mv04.16k.base.m500\endcsname{19.6}
\expandafter\def\csname pold@small.mv04.16k.base.m500.sd\endcsname{0.00}
\expandafter\def\csname pold@small.mv04.16k.base.mbpp\endcsname{22.5}
\expandafter\def\csname pold@small.mv04.16k.base.mbpp.sd\endcsname{0.23}
\expandafter\def\csname pold@small.mv04.16k.dpo.a24\endcsname{0.0}
\expandafter\def\csname pold@small.mv04.16k.dpo.a24.sd\endcsname{0.00}
\expandafter\def\csname pold@small.mv04.16k.dpo.a25\endcsname{0.0}
\expandafter\def\csname pold@small.mv04.16k.dpo.a25.sd\endcsname{0.00}
\expandafter\def\csname pold@small.mv04.16k.dpo.amc\endcsname{5.0}
\expandafter\def\csname pold@small.mv04.16k.dpo.amc.sd\endcsname{0.00}
\expandafter\def\csname pold@small.mv04.16k.dpo.avg\endcsname{14.0}
\expandafter\def\csname pold@small.mv04.16k.dpo.avg.sd\endcsname{0.02}
\expandafter\def\csname pold@small.mv04.16k.dpo.gpqa\endcsname{22.6}
\expandafter\def\csname pold@small.mv04.16k.dpo.gpqa.sd\endcsname{0.29}
\expandafter\def\csname pold@small.mv04.16k.dpo.gsm8k\endcsname{25.0}
\expandafter\def\csname pold@small.mv04.16k.dpo.gsm8k.sd\endcsname{0.00}
\expandafter\def\csname pold@small.mv04.16k.dpo.he\endcsname{28.0}
\expandafter\def\csname pold@small.mv04.16k.dpo.he.sd\endcsname{0.00}
\expandafter\def\csname pold@small.mv04.16k.dpo.ife\endcsname{38.8}
\expandafter\def\csname pold@small.mv04.16k.dpo.ife.sd\endcsname{0.00}
\expandafter\def\csname pold@small.mv04.16k.dpo.jee\endcsname{2.1}
\expandafter\def\csname pold@small.mv04.16k.dpo.jee.sd\endcsname{0.10}
\expandafter\def\csname pold@small.mv04.16k.dpo.lcb\endcsname{1.4}
\expandafter\def\csname pold@small.mv04.16k.dpo.lcb.sd\endcsname{0.00}
\expandafter\def\csname pold@small.mv04.16k.dpo.m500\endcsname{10.1}
\expandafter\def\csname pold@small.mv04.16k.dpo.m500.sd\endcsname{0.42}
\expandafter\def\csname pold@small.mv04.16k.dpo.mbpp\endcsname{20.6}
\expandafter\def\csname pold@small.mv04.16k.dpo.mbpp.sd\endcsname{0.00}
\expandafter\def\csname pold@small.mv04.16k.gpqa.max\endcsname{25.8}
\expandafter\def\csname pold@small.mv04.16k.gpqa.min\endcsname{22.6}
\expandafter\def\csname pold@small.mv04.16k.gsm8k.max\endcsname{29.4}
\expandafter\def\csname pold@small.mv04.16k.gsm8k.min\endcsname{23.6}
\expandafter\def\csname pold@small.mv04.16k.he.max\endcsname{28.7}
\expandafter\def\csname pold@small.mv04.16k.he.min\endcsname{23.2}
\expandafter\def\csname pold@small.mv04.16k.ife.max\endcsname{38.8}
\expandafter\def\csname pold@small.mv04.16k.ife.min\endcsname{35.2}
\expandafter\def\csname pold@small.mv04.16k.jee.max\endcsname{4.1}
\expandafter\def\csname pold@small.mv04.16k.jee.min\endcsname{2.1}
\expandafter\def\csname pold@small.mv04.16k.lcb.max\endcsname{1.4}
\expandafter\def\csname pold@small.mv04.16k.lcb.min\endcsname{1.1}
\expandafter\def\csname pold@small.mv04.16k.m500.max\endcsname{19.6}
\expandafter\def\csname pold@small.mv04.16k.m500.min\endcsname{9.4}
\expandafter\def\csname pold@small.mv04.16k.mbpp.max\endcsname{22.5}
\expandafter\def\csname pold@small.mv04.16k.mbpp.min\endcsname{20.5}
\expandafter\def\csname pold@small.mv04.16k.post.a24.max\endcsname{0.0}
\expandafter\def\csname pold@small.mv04.16k.post.a24.min\endcsname{0.0}
\expandafter\def\csname pold@small.mv04.16k.post.a25.max\endcsname{0.0}
\expandafter\def\csname pold@small.mv04.16k.post.a25.min\endcsname{0.0}
\expandafter\def\csname pold@small.mv04.16k.post.amc.max\endcsname{5.0}
\expandafter\def\csname pold@small.mv04.16k.post.amc.min\endcsname{2.5}
\expandafter\def\csname pold@small.mv04.16k.post.avg.max\endcsname{14.0}
\expandafter\def\csname pold@small.mv04.16k.post.avg.min\endcsname{13.7}
\expandafter\def\csname pold@small.mv04.16k.post.gpqa.max\endcsname{24.1}
\expandafter\def\csname pold@small.mv04.16k.post.gpqa.min\endcsname{22.6}
\expandafter\def\csname pold@small.mv04.16k.post.gsm8k.max\endcsname{25.0}
\expandafter\def\csname pold@small.mv04.16k.post.gsm8k.min\endcsname{23.6}
\expandafter\def\csname pold@small.mv04.16k.post.he.max\endcsname{28.7}
\expandafter\def\csname pold@small.mv04.16k.post.he.min\endcsname{28.0}
\expandafter\def\csname pold@small.mv04.16k.post.ife.max\endcsname{38.8}
\expandafter\def\csname pold@small.mv04.16k.post.ife.min\endcsname{37.7}
\expandafter\def\csname pold@small.mv04.16k.post.jee.max\endcsname{2.8}
\expandafter\def\csname pold@small.mv04.16k.post.jee.min\endcsname{2.1}
\expandafter\def\csname pold@small.mv04.16k.post.lcb.max\endcsname{1.4}
\expandafter\def\csname pold@small.mv04.16k.post.lcb.min\endcsname{1.2}
\expandafter\def\csname pold@small.mv04.16k.post.m500.max\endcsname{10.1}
\expandafter\def\csname pold@small.mv04.16k.post.m500.min\endcsname{9.4}
\expandafter\def\csname pold@small.mv04.16k.post.mbpp.max\endcsname{20.6}
\expandafter\def\csname pold@small.mv04.16k.post.mbpp.min\endcsname{20.5}
\expandafter\def\csname pold@small.mv04.16k.sft.a24\endcsname{0.0}
\expandafter\def\csname pold@small.mv04.16k.sft.a24.sd\endcsname{0.00}
\expandafter\def\csname pold@small.mv04.16k.sft.a25\endcsname{0.0}
\expandafter\def\csname pold@small.mv04.16k.sft.a25.sd\endcsname{0.00}
\expandafter\def\csname pold@small.mv04.16k.sft.amc\endcsname{2.5}
\expandafter\def\csname pold@small.mv04.16k.sft.amc.sd\endcsname{0.00}
\expandafter\def\csname pold@small.mv04.16k.sft.avg\endcsname{13.7}
\expandafter\def\csname pold@small.mv04.16k.sft.avg.sd\endcsname{0.06}
\expandafter\def\csname pold@small.mv04.16k.sft.gpqa\endcsname{24.1}
\expandafter\def\csname pold@small.mv04.16k.sft.gpqa.sd\endcsname{0.29}
\expandafter\def\csname pold@small.mv04.16k.sft.gsm8k\endcsname{23.6}
\expandafter\def\csname pold@small.mv04.16k.sft.gsm8k.sd\endcsname{0.00}
\expandafter\def\csname pold@small.mv04.16k.sft.he\endcsname{28.7}
\expandafter\def\csname pold@small.mv04.16k.sft.he.sd\endcsname{0.00}
\expandafter\def\csname pold@small.mv04.16k.sft.ife\endcsname{37.7}
\expandafter\def\csname pold@small.mv04.16k.sft.ife.sd\endcsname{0.00}
\expandafter\def\csname pold@small.mv04.16k.sft.jee\endcsname{2.8}
\expandafter\def\csname pold@small.mv04.16k.sft.jee.sd\endcsname{0.27}
\expandafter\def\csname pold@small.mv04.16k.sft.lcb\endcsname{1.2}
\expandafter\def\csname pold@small.mv04.16k.sft.lcb.sd\endcsname{0.16}
\expandafter\def\csname pold@small.mv04.16k.sft.m500\endcsname{9.4}
\expandafter\def\csname pold@small.mv04.16k.sft.m500.sd\endcsname{0.20}
\expandafter\def\csname pold@small.mv04.16k.sft.mbpp\endcsname{20.5}
\expandafter\def\csname pold@small.mv04.16k.sft.mbpp.sd\endcsname{0.12}
\expandafter\def\csname pold@small.mv04.4k.a24.max\endcsname{0.0}
\expandafter\def\csname pold@small.mv04.4k.a24.min\endcsname{0.0}
\expandafter\def\csname pold@small.mv04.4k.a25.max\endcsname{0.0}
\expandafter\def\csname pold@small.mv04.4k.a25.min\endcsname{0.0}
\expandafter\def\csname pold@small.mv04.4k.amc.max\endcsname{2.5}
\expandafter\def\csname pold@small.mv04.4k.amc.min\endcsname{0.0}
\expandafter\def\csname pold@small.mv04.4k.avg.max\endcsname{14.1}
\expandafter\def\csname pold@small.mv04.4k.avg.min\endcsname{10.6}
\expandafter\def\csname pold@small.mv04.4k.base.a24\endcsname{0.0}
\expandafter\def\csname pold@small.mv04.4k.base.a24.sd\endcsname{0.00}
\expandafter\def\csname pold@small.mv04.4k.base.a25\endcsname{0.0}
\expandafter\def\csname pold@small.mv04.4k.base.a25.sd\endcsname{0.00}
\expandafter\def\csname pold@small.mv04.4k.base.amc\endcsname{2.5}
\expandafter\def\csname pold@small.mv04.4k.base.amc.sd\endcsname{0.00}
\expandafter\def\csname pold@small.mv04.4k.base.avg\endcsname{10.6}
\expandafter\def\csname pold@small.mv04.4k.base.avg.sd\endcsname{0.04}
\expandafter\def\csname pold@small.mv04.4k.base.gpqa\endcsname{22.9}
\expandafter\def\csname pold@small.mv04.4k.base.gpqa.sd\endcsname{0.58}
\expandafter\def\csname pold@small.mv04.4k.base.gsm8k\endcsname{29.2}
\expandafter\def\csname pold@small.mv04.4k.base.gsm8k.sd\endcsname{0.00}
\expandafter\def\csname pold@small.mv04.4k.base.he\endcsname{25.6}
\expandafter\def\csname pold@small.mv04.4k.base.he.sd\endcsname{0.00}
\expandafter\def\csname pold@small.mv04.4k.base.ife\endcsname{25.6}
\expandafter\def\csname pold@small.mv04.4k.base.ife.sd\endcsname{0.00}
\expandafter\def\csname pold@small.mv04.4k.base.jee\endcsname{0.8}
\expandafter\def\csname pold@small.mv04.4k.base.jee.sd\endcsname{0.13}
\expandafter\def\csname pold@small.mv04.4k.base.lcb\endcsname{0.5}
\expandafter\def\csname pold@small.mv04.4k.base.lcb.sd\endcsname{0.00}
\expandafter\def\csname pold@small.mv04.4k.base.m500\endcsname{1.0}
\expandafter\def\csname pold@small.mv04.4k.base.m500.sd\endcsname{0.00}
\expandafter\def\csname pold@small.mv04.4k.base.mbpp\endcsname{8.6}
\expandafter\def\csname pold@small.mv04.4k.base.mbpp.sd\endcsname{0.00}
\expandafter\def\csname pold@small.mv04.4k.dpo.a24\endcsname{0.0}
\expandafter\def\csname pold@small.mv04.4k.dpo.a24.sd\endcsname{0.00}
\expandafter\def\csname pold@small.mv04.4k.dpo.a25\endcsname{0.0}
\expandafter\def\csname pold@small.mv04.4k.dpo.a25.sd\endcsname{0.00}
\expandafter\def\csname pold@small.mv04.4k.dpo.amc\endcsname{2.5}
\expandafter\def\csname pold@small.mv04.4k.dpo.amc.sd\endcsname{0.00}
\expandafter\def\csname pold@small.mv04.4k.dpo.avg\endcsname{14.1}
\expandafter\def\csname pold@small.mv04.4k.dpo.avg.sd\endcsname{0.03}
\expandafter\def\csname pold@small.mv04.4k.dpo.gpqa\endcsname{27.8}
\expandafter\def\csname pold@small.mv04.4k.dpo.gpqa.sd\endcsname{0.00}
\expandafter\def\csname pold@small.mv04.4k.dpo.gsm8k\endcsname{23.4}
\expandafter\def\csname pold@small.mv04.4k.dpo.gsm8k.sd\endcsname{0.00}
\expandafter\def\csname pold@small.mv04.4k.dpo.he\endcsname{29.3}
\expandafter\def\csname pold@small.mv04.4k.dpo.he.sd\endcsname{0.00}
\expandafter\def\csname pold@small.mv04.4k.dpo.ife\endcsname{34.3}
\expandafter\def\csname pold@small.mv04.4k.dpo.ife.sd\endcsname{0.00}
\expandafter\def\csname pold@small.mv04.4k.dpo.jee\endcsname{2.0}
\expandafter\def\csname pold@small.mv04.4k.dpo.jee.sd\endcsname{0.19}
\expandafter\def\csname pold@small.mv04.4k.dpo.lcb\endcsname{2.7}
\expandafter\def\csname pold@small.mv04.4k.dpo.lcb.sd\endcsname{0.00}
\expandafter\def\csname pold@small.mv04.4k.dpo.m500\endcsname{11.7}
\expandafter\def\csname pold@small.mv04.4k.dpo.m500.sd\endcsname{0.23}
\expandafter\def\csname pold@small.mv04.4k.dpo.mbpp\endcsname{21.6}
\expandafter\def\csname pold@small.mv04.4k.dpo.mbpp.sd\endcsname{0.20}
\expandafter\def\csname pold@small.mv04.4k.gpqa.max\endcsname{27.8}
\expandafter\def\csname pold@small.mv04.4k.gpqa.min\endcsname{22.9}
\expandafter\def\csname pold@small.mv04.4k.gsm8k.max\endcsname{29.2}
\expandafter\def\csname pold@small.mv04.4k.gsm8k.min\endcsname{23.4}
\expandafter\def\csname pold@small.mv04.4k.he.max\endcsname{29.3}
\expandafter\def\csname pold@small.mv04.4k.he.min\endcsname{25.6}
\expandafter\def\csname pold@small.mv04.4k.ife.max\endcsname{34.3}
\expandafter\def\csname pold@small.mv04.4k.ife.min\endcsname{25.6}
\expandafter\def\csname pold@small.mv04.4k.jee.max\endcsname{2.3}
\expandafter\def\csname pold@small.mv04.4k.jee.min\endcsname{0.8}
\expandafter\def\csname pold@small.mv04.4k.lcb.max\endcsname{2.7}
\expandafter\def\csname pold@small.mv04.4k.lcb.min\endcsname{0.5}
\expandafter\def\csname pold@small.mv04.4k.m500.max\endcsname{11.7}
\expandafter\def\csname pold@small.mv04.4k.m500.min\endcsname{1.0}
\expandafter\def\csname pold@small.mv04.4k.mbpp.max\endcsname{22.4}
\expandafter\def\csname pold@small.mv04.4k.mbpp.min\endcsname{8.6}
\expandafter\def\csname pold@small.mv04.4k.post.a24.max\endcsname{0.0}
\expandafter\def\csname pold@small.mv04.4k.post.a24.min\endcsname{0.0}
\expandafter\def\csname pold@small.mv04.4k.post.a25.max\endcsname{0.0}
\expandafter\def\csname pold@small.mv04.4k.post.a25.min\endcsname{0.0}
\expandafter\def\csname pold@small.mv04.4k.post.amc.max\endcsname{2.5}
\expandafter\def\csname pold@small.mv04.4k.post.amc.min\endcsname{0.0}
\expandafter\def\csname pold@small.mv04.4k.post.avg.max\endcsname{14.1}
\expandafter\def\csname pold@small.mv04.4k.post.avg.min\endcsname{13.4}
\expandafter\def\csname pold@small.mv04.4k.post.gpqa.max\endcsname{27.8}
\expandafter\def\csname pold@small.mv04.4k.post.gpqa.min\endcsname{27.3}
\expandafter\def\csname pold@small.mv04.4k.post.gsm8k.max\endcsname{23.4}
\expandafter\def\csname pold@small.mv04.4k.post.gsm8k.min\endcsname{23.4}
\expandafter\def\csname pold@small.mv04.4k.post.he.max\endcsname{29.3}
\expandafter\def\csname pold@small.mv04.4k.post.he.min\endcsname{28.0}
\expandafter\def\csname pold@small.mv04.4k.post.ife.max\endcsname{34.3}
\expandafter\def\csname pold@small.mv04.4k.post.ife.min\endcsname{32.5}
\expandafter\def\csname pold@small.mv04.4k.post.jee.max\endcsname{2.3}
\expandafter\def\csname pold@small.mv04.4k.post.jee.min\endcsname{2.0}
\expandafter\def\csname pold@small.mv04.4k.post.lcb.max\endcsname{2.7}
\expandafter\def\csname pold@small.mv04.4k.post.lcb.min\endcsname{2.7}
\expandafter\def\csname pold@small.mv04.4k.post.m500.max\endcsname{11.7}
\expandafter\def\csname pold@small.mv04.4k.post.m500.min\endcsname{9.1}
\expandafter\def\csname pold@small.mv04.4k.post.mbpp.max\endcsname{22.4}
\expandafter\def\csname pold@small.mv04.4k.post.mbpp.min\endcsname{21.6}
\expandafter\def\csname pold@small.mv04.4k.sft.a24\endcsname{0.0}
\expandafter\def\csname pold@small.mv04.4k.sft.a24.sd\endcsname{0.00}
\expandafter\def\csname pold@small.mv04.4k.sft.a25\endcsname{0.0}
\expandafter\def\csname pold@small.mv04.4k.sft.a25.sd\endcsname{0.00}
\expandafter\def\csname pold@small.mv04.4k.sft.amc\endcsname{0.0}
\expandafter\def\csname pold@small.mv04.4k.sft.amc.sd\endcsname{0.00}
\expandafter\def\csname pold@small.mv04.4k.sft.avg\endcsname{13.4}
\expandafter\def\csname pold@small.mv04.4k.sft.avg.sd\endcsname{0.04}
\expandafter\def\csname pold@small.mv04.4k.sft.gpqa\endcsname{27.3}
\expandafter\def\csname pold@small.mv04.4k.sft.gpqa.sd\endcsname{0.00}
\expandafter\def\csname pold@small.mv04.4k.sft.gsm8k\endcsname{23.4}
\expandafter\def\csname pold@small.mv04.4k.sft.gsm8k.sd\endcsname{0.00}
\expandafter\def\csname pold@small.mv04.4k.sft.he\endcsname{28.0}
\expandafter\def\csname pold@small.mv04.4k.sft.he.sd\endcsname{0.00}
\expandafter\def\csname pold@small.mv04.4k.sft.ife\endcsname{32.5}
\expandafter\def\csname pold@small.mv04.4k.sft.ife.sd\endcsname{0.00}
\expandafter\def\csname pold@small.mv04.4k.sft.jee\endcsname{2.3}
\expandafter\def\csname pold@small.mv04.4k.sft.jee.sd\endcsname{0.08}
\expandafter\def\csname pold@small.mv04.4k.sft.lcb\endcsname{2.7}
\expandafter\def\csname pold@small.mv04.4k.sft.lcb.sd\endcsname{0.00}
\expandafter\def\csname pold@small.mv04.4k.sft.m500\endcsname{9.1}
\expandafter\def\csname pold@small.mv04.4k.sft.m500.sd\endcsname{0.12}
\expandafter\def\csname pold@small.mv04.4k.sft.mbpp\endcsname{22.4}
\expandafter\def\csname pold@small.mv04.4k.sft.mbpp.sd\endcsname{0.35}
\expandafter\def\csname pold@small.mv04.a24.max\endcsname{0.0}
\expandafter\def\csname pold@small.mv04.a24.min\endcsname{0.0}
\expandafter\def\csname pold@small.mv04.a25.max\endcsname{0.0}
\expandafter\def\csname pold@small.mv04.a25.min\endcsname{0.0}
\expandafter\def\csname pold@small.mv04.amc.max\endcsname{8.3}
\expandafter\def\csname pold@small.mv04.amc.min\endcsname{0.0}
\expandafter\def\csname pold@small.mv04.avg.max\endcsname{15.4}
\expandafter\def\csname pold@small.mv04.avg.min\endcsname{10.6}
\expandafter\def\csname pold@small.mv04.gpqa.max\endcsname{27.8}
\expandafter\def\csname pold@small.mv04.gpqa.min\endcsname{22.6}
\expandafter\def\csname pold@small.mv04.gsm8k.max\endcsname{29.4}
\expandafter\def\csname pold@small.mv04.gsm8k.min\endcsname{23.4}
\expandafter\def\csname pold@small.mv04.he.max\endcsname{29.3}
\expandafter\def\csname pold@small.mv04.he.min\endcsname{23.2}
\expandafter\def\csname pold@small.mv04.ife.max\endcsname{38.8}
\expandafter\def\csname pold@small.mv04.ife.min\endcsname{25.6}
\expandafter\def\csname pold@small.mv04.jee.max\endcsname{4.1}
\expandafter\def\csname pold@small.mv04.jee.min\endcsname{0.8}
\expandafter\def\csname pold@small.mv04.lcb.max\endcsname{2.7}
\expandafter\def\csname pold@small.mv04.lcb.min\endcsname{0.5}
\expandafter\def\csname pold@small.mv04.m500.max\endcsname{19.6}
\expandafter\def\csname pold@small.mv04.m500.min\endcsname{1.0}
\expandafter\def\csname pold@small.mv04.mbpp.max\endcsname{22.5}
\expandafter\def\csname pold@small.mv04.mbpp.min\endcsname{8.6}
\expandafter\def\csname pold@small.mv04.post.a24.max\endcsname{0.0}
\expandafter\def\csname pold@small.mv04.post.a24.min\endcsname{0.0}
\expandafter\def\csname pold@small.mv04.post.a25.max\endcsname{0.0}
\expandafter\def\csname pold@small.mv04.post.a25.min\endcsname{0.0}
\expandafter\def\csname pold@small.mv04.post.amc.max\endcsname{5.0}
\expandafter\def\csname pold@small.mv04.post.amc.min\endcsname{0.0}
\expandafter\def\csname pold@small.mv04.post.avg.max\endcsname{14.1}
\expandafter\def\csname pold@small.mv04.post.avg.min\endcsname{13.4}
\expandafter\def\csname pold@small.mv04.post.gpqa.max\endcsname{27.8}
\expandafter\def\csname pold@small.mv04.post.gpqa.min\endcsname{22.6}
\expandafter\def\csname pold@small.mv04.post.gsm8k.max\endcsname{25.0}
\expandafter\def\csname pold@small.mv04.post.gsm8k.min\endcsname{23.4}
\expandafter\def\csname pold@small.mv04.post.he.max\endcsname{29.3}
\expandafter\def\csname pold@small.mv04.post.he.min\endcsname{28.0}
\expandafter\def\csname pold@small.mv04.post.ife.max\endcsname{38.8}
\expandafter\def\csname pold@small.mv04.post.ife.min\endcsname{32.5}
\expandafter\def\csname pold@small.mv04.post.jee.max\endcsname{2.8}
\expandafter\def\csname pold@small.mv04.post.jee.min\endcsname{2.0}
\expandafter\def\csname pold@small.mv04.post.lcb.max\endcsname{2.7}
\expandafter\def\csname pold@small.mv04.post.lcb.min\endcsname{1.2}
\expandafter\def\csname pold@small.mv04.post.m500.max\endcsname{11.7}
\expandafter\def\csname pold@small.mv04.post.m500.min\endcsname{9.1}
\expandafter\def\csname pold@small.mv04.post.mbpp.max\endcsname{22.4}
\expandafter\def\csname pold@small.mv04.post.mbpp.min\endcsname{20.5}

\providecommand{\ptwoan}[1]{\ifcsname ptwoan@#1\endcsname\csname ptwoan@#1\endcsname\else\textbf{??#1??}\fi}
\expandafter\def\csname ptwoan@comma.sft-ar.change.code\endcsname{\ensuremath{-6.7}}
\expandafter\def\csname ptwoan@comma.sft-ar.change.code.ci\endcsname{\ensuremath{[-10.3, -3.2]}}
\expandafter\def\csname ptwoan@comma.sft-ar.change.code.hi\endcsname{\ensuremath{-3.2}}
\expandafter\def\csname ptwoan@comma.sft-ar.change.code.lo\endcsname{\ensuremath{-10.3}}
\expandafter\def\csname ptwoan@comma.sft-ar.change.code.q\endcsname{\ensuremath{q = 0.003}}
\expandafter\def\csname ptwoan@comma.sft-ar.change.if\endcsname{\ensuremath{-11.5}}
\expandafter\def\csname ptwoan@comma.sft-ar.change.if.ci\endcsname{\ensuremath{[-14.9, -8.0]}}
\expandafter\def\csname ptwoan@comma.sft-ar.change.if.hi\endcsname{\ensuremath{-8.0}}
\expandafter\def\csname ptwoan@comma.sft-ar.change.if.lo\endcsname{\ensuremath{-14.9}}
\expandafter\def\csname ptwoan@comma.sft-ar.change.if.q\endcsname{\ensuremath{q < 0.001}}
\expandafter\def\csname ptwoan@comma.sft-ar.change.math\endcsname{\ensuremath{-0.4}}
\expandafter\def\csname ptwoan@comma.sft-ar.change.math.ci\endcsname{\ensuremath{[-1.2, +0.4]}}
\expandafter\def\csname ptwoan@comma.sft-ar.change.math.hi\endcsname{\ensuremath{+0.4}}
\expandafter\def\csname ptwoan@comma.sft-ar.change.math.lo\endcsname{\ensuremath{-1.2}}
\expandafter\def\csname ptwoan@comma.sft-ar.change.math.q\endcsname{\ensuremath{q = 0.521}}
\expandafter\def\csname ptwoan@comma.sft-ar.change.nonmath\endcsname{\ensuremath{-5.5}}
\expandafter\def\csname ptwoan@comma.sft-ar.change.nonmath.ci\endcsname{\ensuremath{[-7.6, -3.5]}}
\expandafter\def\csname ptwoan@comma.sft-ar.change.nonmath.hi\endcsname{\ensuremath{-3.5}}
\expandafter\def\csname ptwoan@comma.sft-ar.change.nonmath.lo\endcsname{\ensuremath{-7.6}}
\expandafter\def\csname ptwoan@comma.sft-ar.change.nonmath.q\endcsname{\ensuremath{q = 0.002}}
\expandafter\def\csname ptwoan@comma.sft-ar.change.sci\endcsname{\ensuremath{-0.6}}
\expandafter\def\csname ptwoan@comma.sft-ar.change.sci.ci\endcsname{\ensuremath{[-3.4, +2.2]}}
\expandafter\def\csname ptwoan@comma.sft-ar.change.sci.hi\endcsname{\ensuremath{+2.2}}
\expandafter\def\csname ptwoan@comma.sft-ar.change.sci.lo\endcsname{\ensuremath{-3.4}}
\expandafter\def\csname ptwoan@comma.sft-ar.change.sci.q\endcsname{\ensuremath{q = 0.877}}
\expandafter\def\csname ptwoan@comma.sft-ar.cutoff.a24\endcsname{0.0}
\expandafter\def\csname ptwoan@comma.sft-ar.cutoff.a25\endcsname{0.0}
\expandafter\def\csname ptwoan@comma.sft-ar.cutoff.amc\endcsname{0.0}
\expandafter\def\csname ptwoan@comma.sft-ar.cutoff.gpqa\endcsname{0.0}
\expandafter\def\csname ptwoan@comma.sft-ar.cutoff.gsm8k\endcsname{3.7}
\expandafter\def\csname ptwoan@comma.sft-ar.cutoff.he\endcsname{25.8}
\expandafter\def\csname ptwoan@comma.sft-ar.cutoff.ife\endcsname{44.4}
\expandafter\def\csname ptwoan@comma.sft-ar.cutoff.jee\endcsname{0.0}
\expandafter\def\csname ptwoan@comma.sft-ar.cutoff.lcb\endcsname{57.9}
\expandafter\def\csname ptwoan@comma.sft-ar.cutoff.m500\endcsname{0.0}
\expandafter\def\csname ptwoan@comma.sft-ar.cutoff.mbpp\endcsname{18.0}
\expandafter\def\csname ptwoan@comma.sft-ar.noanswer.a24\endcsname{34.4}
\expandafter\def\csname ptwoan@comma.sft-ar.noanswer.a25\endcsname{70.0}
\expandafter\def\csname ptwoan@comma.sft-ar.noanswer.amc\endcsname{34.2}
\expandafter\def\csname ptwoan@comma.sft-ar.noanswer.jee\endcsname{28.9}
\expandafter\def\csname ptwoan@comma.sft-ar.noanswer.m500\endcsname{23.1}
\expandafter\def\csname ptwoan@comma.sft-ar.nocode.he\endcsname{7.1}
\expandafter\def\csname ptwoan@comma.sft-ar.nocode.lcb\endcsname{36.8}
\expandafter\def\csname ptwoan@comma.sft-ar.nocode.mbpp\endcsname{4.9}
\expandafter\def\csname ptwoan@comma.sft-nc.change.code\endcsname{\ensuremath{-5.4}}
\expandafter\def\csname ptwoan@comma.sft-nc.change.code.ci\endcsname{\ensuremath{[-9.2, -1.8]}}
\expandafter\def\csname ptwoan@comma.sft-nc.change.code.hi\endcsname{\ensuremath{-1.8}}
\expandafter\def\csname ptwoan@comma.sft-nc.change.code.lo\endcsname{\ensuremath{-9.2}}
\expandafter\def\csname ptwoan@comma.sft-nc.change.code.q\endcsname{\ensuremath{q = 0.013}}
\expandafter\def\csname ptwoan@comma.sft-nc.change.if\endcsname{\ensuremath{-7.8}}
\expandafter\def\csname ptwoan@comma.sft-nc.change.if.ci\endcsname{\ensuremath{[-11.1, -4.4]}}
\expandafter\def\csname ptwoan@comma.sft-nc.change.if.hi\endcsname{\ensuremath{-4.4}}
\expandafter\def\csname ptwoan@comma.sft-nc.change.if.lo\endcsname{\ensuremath{-11.1}}
\expandafter\def\csname ptwoan@comma.sft-nc.change.if.q\endcsname{\ensuremath{q < 0.001}}
\expandafter\def\csname ptwoan@comma.sft-nc.change.math\endcsname{\ensuremath{+0.0}}
\expandafter\def\csname ptwoan@comma.sft-nc.change.math.ci\endcsname{\ensuremath{[-0.9, +0.8]}}
\expandafter\def\csname ptwoan@comma.sft-nc.change.math.hi\endcsname{\ensuremath{+0.8}}
\expandafter\def\csname ptwoan@comma.sft-nc.change.math.lo\endcsname{\ensuremath{-0.9}}
\expandafter\def\csname ptwoan@comma.sft-nc.change.math.q\endcsname{\ensuremath{q = 0.930}}
\expandafter\def\csname ptwoan@comma.sft-nc.change.nonmath\endcsname{\ensuremath{-3.7}}
\expandafter\def\csname ptwoan@comma.sft-nc.change.nonmath.ci\endcsname{\ensuremath{[-5.8, -1.4]}}
\expandafter\def\csname ptwoan@comma.sft-nc.change.nonmath.hi\endcsname{\ensuremath{-1.4}}
\expandafter\def\csname ptwoan@comma.sft-nc.change.nonmath.lo\endcsname{\ensuremath{-5.8}}
\expandafter\def\csname ptwoan@comma.sft-nc.change.nonmath.q\endcsname{\ensuremath{q = 0.002}}
\expandafter\def\csname ptwoan@comma.sft-nc.change.sci\endcsname{\ensuremath{+0.9}}
\expandafter\def\csname ptwoan@comma.sft-nc.change.sci.ci\endcsname{\ensuremath{[-2.1, +3.8]}}
\expandafter\def\csname ptwoan@comma.sft-nc.change.sci.hi\endcsname{\ensuremath{+3.8}}
\expandafter\def\csname ptwoan@comma.sft-nc.change.sci.lo\endcsname{\ensuremath{-2.1}}
\expandafter\def\csname ptwoan@comma.sft-nc.change.sci.q\endcsname{\ensuremath{q = 0.836}}
\expandafter\def\csname ptwoan@comma.sft-nc.cutoff.a24\endcsname{0.0}
\expandafter\def\csname ptwoan@comma.sft-nc.cutoff.a25\endcsname{0.0}
\expandafter\def\csname ptwoan@comma.sft-nc.cutoff.amc\endcsname{0.0}
\expandafter\def\csname ptwoan@comma.sft-nc.cutoff.gpqa\endcsname{0.0}
\expandafter\def\csname ptwoan@comma.sft-nc.cutoff.gsm8k\endcsname{2.7}
\expandafter\def\csname ptwoan@comma.sft-nc.cutoff.he\endcsname{20.1}
\expandafter\def\csname ptwoan@comma.sft-nc.cutoff.ife\endcsname{19.4}
\expandafter\def\csname ptwoan@comma.sft-nc.cutoff.jee\endcsname{0.0}
\expandafter\def\csname ptwoan@comma.sft-nc.cutoff.lcb\endcsname{53.4}
\expandafter\def\csname ptwoan@comma.sft-nc.cutoff.m500\endcsname{0.0}
\expandafter\def\csname ptwoan@comma.sft-nc.cutoff.mbpp\endcsname{20.3}
\expandafter\def\csname ptwoan@comma.sft-nc.noanswer.a24\endcsname{36.7}
\expandafter\def\csname ptwoan@comma.sft-nc.noanswer.a25\endcsname{78.9}
\expandafter\def\csname ptwoan@comma.sft-nc.noanswer.amc\endcsname{31.7}
\expandafter\def\csname ptwoan@comma.sft-nc.noanswer.jee\endcsname{33.9}
\expandafter\def\csname ptwoan@comma.sft-nc.noanswer.m500\endcsname{23.8}
\expandafter\def\csname ptwoan@comma.sft-nc.nocode.he\endcsname{5.1}
\expandafter\def\csname ptwoan@comma.sft-nc.nocode.lcb\endcsname{30.8}
\expandafter\def\csname ptwoan@comma.sft-nc.nocode.mbpp\endcsname{5.3}
\expandafter\def\csname ptwoan@comma.sft-ot3.change.avg\endcsname{\ensuremath{-4.0}}
\expandafter\def\csname ptwoan@comma.sft-ot3.change.avg.ci\endcsname{\ensuremath{[-5.1, -3.0]}}
\expandafter\def\csname ptwoan@comma.sft-ot3.change.avg.hi\endcsname{\ensuremath{-3.0}}
\expandafter\def\csname ptwoan@comma.sft-ot3.change.avg.lo\endcsname{\ensuremath{-5.1}}
\expandafter\def\csname ptwoan@comma.sft-ot3.change.avg.q\endcsname{\ensuremath{q < 0.001}}
\expandafter\def\csname ptwoan@comma.sft-ot3.change.code\endcsname{\ensuremath{-9.9}}
\expandafter\def\csname ptwoan@comma.sft-ot3.change.code.ci\endcsname{\ensuremath{[-12.6, -7.2]}}
\expandafter\def\csname ptwoan@comma.sft-ot3.change.code.hi\endcsname{\ensuremath{-7.2}}
\expandafter\def\csname ptwoan@comma.sft-ot3.change.code.lo\endcsname{\ensuremath{-12.6}}
\expandafter\def\csname ptwoan@comma.sft-ot3.change.code.q\endcsname{\ensuremath{q = 0.003}}
\expandafter\def\csname ptwoan@comma.sft-ot3.change.if\endcsname{\ensuremath{-10.1}}
\expandafter\def\csname ptwoan@comma.sft-ot3.change.if.ci\endcsname{\ensuremath{[-13.5, -6.6]}}
\expandafter\def\csname ptwoan@comma.sft-ot3.change.if.hi\endcsname{\ensuremath{-6.6}}
\expandafter\def\csname ptwoan@comma.sft-ot3.change.if.lo\endcsname{\ensuremath{-13.5}}
\expandafter\def\csname ptwoan@comma.sft-ot3.change.if.q\endcsname{\ensuremath{q < 0.001}}
\expandafter\def\csname ptwoan@comma.sft-ot3.change.math\endcsname{\ensuremath{-0.3}}
\expandafter\def\csname ptwoan@comma.sft-ot3.change.math.ci\endcsname{\ensuremath{[-1.2, +0.4]}}
\expandafter\def\csname ptwoan@comma.sft-ot3.change.math.hi\endcsname{\ensuremath{+0.4}}
\expandafter\def\csname ptwoan@comma.sft-ot3.change.math.lo\endcsname{\ensuremath{-1.2}}
\expandafter\def\csname ptwoan@comma.sft-ot3.change.math.q\endcsname{\ensuremath{q = 0.551}}
\expandafter\def\csname ptwoan@comma.sft-ot3.change.nonmath\endcsname{\ensuremath{-7.0}}
\expandafter\def\csname ptwoan@comma.sft-ot3.change.nonmath.ci\endcsname{\ensuremath{[-8.8, -5.2]}}
\expandafter\def\csname ptwoan@comma.sft-ot3.change.nonmath.hi\endcsname{\ensuremath{-5.2}}
\expandafter\def\csname ptwoan@comma.sft-ot3.change.nonmath.lo\endcsname{\ensuremath{-8.8}}
\expandafter\def\csname ptwoan@comma.sft-ot3.change.nonmath.q\endcsname{\ensuremath{q = 0.002}}
\expandafter\def\csname ptwoan@comma.sft-ot3.change.sci\endcsname{\ensuremath{-1.3}}
\expandafter\def\csname ptwoan@comma.sft-ot3.change.sci.ci\endcsname{\ensuremath{[-4.4, +1.9]}}
\expandafter\def\csname ptwoan@comma.sft-ot3.change.sci.hi\endcsname{\ensuremath{+1.9}}
\expandafter\def\csname ptwoan@comma.sft-ot3.change.sci.lo\endcsname{\ensuremath{-4.4}}
\expandafter\def\csname ptwoan@comma.sft-ot3.change.sci.q\endcsname{\ensuremath{q = 0.712}}
\expandafter\def\csname ptwoan@comma.sft-ot3.cutoff.a24\endcsname{85.6}
\expandafter\def\csname ptwoan@comma.sft-ot3.cutoff.a25\endcsname{100.0}
\expandafter\def\csname ptwoan@comma.sft-ot3.cutoff.amc\endcsname{86.7}
\expandafter\def\csname ptwoan@comma.sft-ot3.cutoff.gpqa\endcsname{68.0}
\expandafter\def\csname ptwoan@comma.sft-ot3.cutoff.gsm8k\endcsname{11.9}
\expandafter\def\csname ptwoan@comma.sft-ot3.cutoff.he\endcsname{91.1}
\expandafter\def\csname ptwoan@comma.sft-ot3.cutoff.ife\endcsname{71.9}
\expandafter\def\csname ptwoan@comma.sft-ot3.cutoff.jee\endcsname{79.0}
\expandafter\def\csname ptwoan@comma.sft-ot3.cutoff.lcb\endcsname{99.3}
\expandafter\def\csname ptwoan@comma.sft-ot3.cutoff.m500\endcsname{79.0}
\expandafter\def\csname ptwoan@comma.sft-ot3.cutoff.mbpp\endcsname{95.1}
\expandafter\def\csname ptwoan@comma.sft-ot3.noanswer.a24\endcsname{80.0}
\expandafter\def\csname ptwoan@comma.sft-ot3.noanswer.a25\endcsname{97.8}
\expandafter\def\csname ptwoan@comma.sft-ot3.noanswer.amc\endcsname{78.3}
\expandafter\def\csname ptwoan@comma.sft-ot3.noanswer.jee\endcsname{66.9}
\expandafter\def\csname ptwoan@comma.sft-ot3.noanswer.m500\endcsname{67.1}
\expandafter\def\csname ptwoan@comma.sft-ot3.nocode.he\endcsname{9.1}
\expandafter\def\csname ptwoan@comma.sft-ot3.nocode.lcb\endcsname{53.3}
\expandafter\def\csname ptwoan@comma.sft-ot3.nocode.mbpp\endcsname{5.0}
\expandafter\def\csname ptwoan@comma.sft-sr.change.code\endcsname{\ensuremath{-9.1}}
\expandafter\def\csname ptwoan@comma.sft-sr.change.code.ci\endcsname{\ensuremath{[-12.0, -6.2]}}
\expandafter\def\csname ptwoan@comma.sft-sr.change.code.hi\endcsname{\ensuremath{-6.2}}
\expandafter\def\csname ptwoan@comma.sft-sr.change.code.lo\endcsname{\ensuremath{-12.0}}
\expandafter\def\csname ptwoan@comma.sft-sr.change.code.q\endcsname{\ensuremath{q = 0.003}}
\expandafter\def\csname ptwoan@comma.sft-sr.change.if\endcsname{\ensuremath{-6.2}}
\expandafter\def\csname ptwoan@comma.sft-sr.change.if.ci\endcsname{\ensuremath{[-9.9, -2.8]}}
\expandafter\def\csname ptwoan@comma.sft-sr.change.if.hi\endcsname{\ensuremath{-2.8}}
\expandafter\def\csname ptwoan@comma.sft-sr.change.if.lo\endcsname{\ensuremath{-9.9}}
\expandafter\def\csname ptwoan@comma.sft-sr.change.if.q\endcsname{\ensuremath{q = 0.004}}
\expandafter\def\csname ptwoan@comma.sft-sr.change.math\endcsname{\ensuremath{-0.5}}
\expandafter\def\csname ptwoan@comma.sft-sr.change.math.ci\endcsname{\ensuremath{[-1.3, +0.2]}}
\expandafter\def\csname ptwoan@comma.sft-sr.change.math.hi\endcsname{\ensuremath{+0.2}}
\expandafter\def\csname ptwoan@comma.sft-sr.change.math.lo\endcsname{\ensuremath{-1.3}}
\expandafter\def\csname ptwoan@comma.sft-sr.change.math.q\endcsname{\ensuremath{q = 0.293}}
\expandafter\def\csname ptwoan@comma.sft-sr.change.nonmath\endcsname{\ensuremath{-6.3}}
\expandafter\def\csname ptwoan@comma.sft-sr.change.nonmath.ci\endcsname{\ensuremath{[-8.1, -4.5]}}
\expandafter\def\csname ptwoan@comma.sft-sr.change.nonmath.hi\endcsname{\ensuremath{-4.5}}
\expandafter\def\csname ptwoan@comma.sft-sr.change.nonmath.lo\endcsname{\ensuremath{-8.1}}
\expandafter\def\csname ptwoan@comma.sft-sr.change.nonmath.q\endcsname{\ensuremath{q = 0.002}}
\expandafter\def\csname ptwoan@comma.sft-sr.change.sci\endcsname{\ensuremath{-2.0}}
\expandafter\def\csname ptwoan@comma.sft-sr.change.sci.ci\endcsname{\ensuremath{[-4.8, +0.9]}}
\expandafter\def\csname ptwoan@comma.sft-sr.change.sci.hi\endcsname{\ensuremath{+0.9}}
\expandafter\def\csname ptwoan@comma.sft-sr.change.sci.lo\endcsname{\ensuremath{-4.8}}
\expandafter\def\csname ptwoan@comma.sft-sr.change.sci.q\endcsname{\ensuremath{q = 0.383}}
\expandafter\def\csname ptwoan@comma.sft-sr.cutoff.a24\endcsname{0.0}
\expandafter\def\csname ptwoan@comma.sft-sr.cutoff.a25\endcsname{0.0}
\expandafter\def\csname ptwoan@comma.sft-sr.cutoff.amc\endcsname{0.0}
\expandafter\def\csname ptwoan@comma.sft-sr.cutoff.gpqa\endcsname{0.0}
\expandafter\def\csname ptwoan@comma.sft-sr.cutoff.gsm8k\endcsname{14.9}
\expandafter\def\csname ptwoan@comma.sft-sr.cutoff.he\endcsname{47.0}
\expandafter\def\csname ptwoan@comma.sft-sr.cutoff.ife\endcsname{67.5}
\expandafter\def\csname ptwoan@comma.sft-sr.cutoff.jee\endcsname{0.0}
\expandafter\def\csname ptwoan@comma.sft-sr.cutoff.lcb\endcsname{86.5}
\expandafter\def\csname ptwoan@comma.sft-sr.cutoff.m500\endcsname{0.0}
\expandafter\def\csname ptwoan@comma.sft-sr.cutoff.mbpp\endcsname{54.1}
\expandafter\def\csname ptwoan@comma.sft-sr.noanswer.a24\endcsname{88.9}
\expandafter\def\csname ptwoan@comma.sft-sr.noanswer.a25\endcsname{95.6}
\expandafter\def\csname ptwoan@comma.sft-sr.noanswer.amc\endcsname{60.0}
\expandafter\def\csname ptwoan@comma.sft-sr.noanswer.jee\endcsname{57.0}
\expandafter\def\csname ptwoan@comma.sft-sr.noanswer.m500\endcsname{46.7}
\expandafter\def\csname ptwoan@comma.sft-sr.nocode.he\endcsname{5.9}
\expandafter\def\csname ptwoan@comma.sft-sr.nocode.lcb\endcsname{46.8}
\expandafter\def\csname ptwoan@comma.sft-sr.nocode.mbpp\endcsname{5.8}
\expandafter\def\csname ptwoan@comma.sft.cutoff.a24\endcsname{3.3}
\expandafter\def\csname ptwoan@comma.sft.cutoff.a25\endcsname{11.1}
\expandafter\def\csname ptwoan@comma.sft.cutoff.amc\endcsname{3.3}
\expandafter\def\csname ptwoan@comma.sft.cutoff.gpqa\endcsname{0.0}
\expandafter\def\csname ptwoan@comma.sft.cutoff.gsm8k\endcsname{2.0}
\expandafter\def\csname ptwoan@comma.sft.cutoff.he\endcsname{0.0}
\expandafter\def\csname ptwoan@comma.sft.cutoff.ife\endcsname{3.2}
\expandafter\def\csname ptwoan@comma.sft.cutoff.jee\endcsname{1.7}
\expandafter\def\csname ptwoan@comma.sft.cutoff.lcb\endcsname{0.9}
\expandafter\def\csname ptwoan@comma.sft.cutoff.m500\endcsname{1.8}
\expandafter\def\csname ptwoan@comma.sft.cutoff.mbpp\endcsname{0.5}
\expandafter\def\csname ptwoan@comma.sft.noanswer.a24\endcsname{47.8}
\expandafter\def\csname ptwoan@comma.sft.noanswer.a25\endcsname{23.3}
\expandafter\def\csname ptwoan@comma.sft.noanswer.amc\endcsname{50.0}
\expandafter\def\csname ptwoan@comma.sft.noanswer.jee\endcsname{15.8}
\expandafter\def\csname ptwoan@comma.sft.noanswer.m500\endcsname{39.6}
\expandafter\def\csname ptwoan@comma.sft.nocode.he\endcsname{1.2}
\expandafter\def\csname ptwoan@comma.sft.nocode.lcb\endcsname{0.1}
\expandafter\def\csname ptwoan@comma.sft.nocode.mbpp\endcsname{0.0}
\expandafter\def\csname ptwoan@count.if-declines\endcsname{thirty}
\expandafter\def\csname ptwoan@count.loo\endcsname{thirty}
\expandafter\def\csname ptwoan@count.loo-above-zero\endcsname{thirty}
\expandafter\def\csname ptwoan@count.loo-above-zero.phrase\endcsname{all thirty}
\expandafter\def\csname ptwoan@count.reasoning-runs\endcsname{thirty-one}
\expandafter\def\csname ptwoan@cutoff.matched.sft-ot3.but-gsm8k.max\endcsname{100.0}
\expandafter\def\csname ptwoan@cutoff.matched.sft-ot3.but-gsm8k.min\endcsname{53.2}
\expandafter\def\csname ptwoan@cutoff.matched.sft-ot3.ife.max\endcsname{79.9}
\expandafter\def\csname ptwoan@cutoff.matched.sft-ot3.ife.min\endcsname{64.9}
\expandafter\def\csname ptwoan@cutoff.matched.sft-ot3.max\endcsname{100.0}
\expandafter\def\csname ptwoan@cutoff.matched.sft-ot3.min\endcsname{11.9}
\expandafter\def\csname ptwoan@cutoff.matched.sft.ife.max\endcsname{4.7}
\expandafter\def\csname ptwoan@cutoff.matched.sft.ife.min\endcsname{1.9}
\expandafter\def\csname ptwoan@cutoff.matched.sft.max\endcsname{12.2}
\expandafter\def\csname ptwoan@cutoff.matched.sft.min\endcsname{0.0}
\expandafter\def\csname ptwoan@cutoff.qwen3.sft-ot3.max\endcsname{0.1}
\expandafter\def\csname ptwoan@cutoff.qwen3.sft-ot3.min\endcsname{0.0}
\expandafter\def\csname ptwoan@endpoint.comma.contest.ot3\endcsname{\ensuremath{+24.8}}
\expandafter\def\csname ptwoan@endpoint.comma.contest.ot3.ci\endcsname{\ensuremath{[+18.1, +31.7]}}
\expandafter\def\csname ptwoan@endpoint.comma.contest.ot3.hi\endcsname{\ensuremath{+31.7}}
\expandafter\def\csname ptwoan@endpoint.comma.contest.ot3.lo\endcsname{\ensuremath{+18.1}}
\expandafter\def\csname ptwoan@endpoint.comma.contest.ot3.q\endcsname{\ensuremath{q < 0.001}}
\expandafter\def\csname ptwoan@endpoint.comma.contest.sft\endcsname{\ensuremath{+1.9}}
\expandafter\def\csname ptwoan@endpoint.comma.contest.sft.ci\endcsname{\ensuremath{[-0.3, +4.3]}}
\expandafter\def\csname ptwoan@endpoint.comma.contest.sft.hi\endcsname{\ensuremath{+4.3}}
\expandafter\def\csname ptwoan@endpoint.comma.contest.sft.lo\endcsname{\ensuremath{-0.3}}
\expandafter\def\csname ptwoan@endpoint.comma.contest.sft.q\endcsname{\ensuremath{q = 0.088}}
\expandafter\def\csname ptwoan@endpoint.comma.contest.widening\endcsname{\ensuremath{+22.9}}
\expandafter\def\csname ptwoan@endpoint.comma.contest.widening.ci\endcsname{\ensuremath{[+16.9, +29.8]}}
\expandafter\def\csname ptwoan@endpoint.comma.contest.widening.hi\endcsname{\ensuremath{+29.8}}
\expandafter\def\csname ptwoan@endpoint.comma.contest.widening.lo\endcsname{\ensuremath{+16.9}}
\expandafter\def\csname ptwoan@endpoint.comma.contest.widening.q\endcsname{\ensuremath{q < 0.001}}
\expandafter\def\csname ptwoan@endpoint.comma.if.ot3\endcsname{\ensuremath{+5.3}}
\expandafter\def\csname ptwoan@endpoint.comma.if.ot3.ci\endcsname{\ensuremath{[+3.8, +6.9]}}
\expandafter\def\csname ptwoan@endpoint.comma.if.ot3.hi\endcsname{\ensuremath{+6.9}}
\expandafter\def\csname ptwoan@endpoint.comma.if.ot3.lo\endcsname{\ensuremath{+3.8}}
\expandafter\def\csname ptwoan@endpoint.comma.if.ot3.q\endcsname{\ensuremath{q = 0.001}}
\expandafter\def\csname ptwoan@endpoint.comma.loo.a24\endcsname{\ensuremath{+42.2}}
\expandafter\def\csname ptwoan@endpoint.comma.loo.a24.ci\endcsname{\ensuremath{[+37.8, +46.8]}}
\expandafter\def\csname ptwoan@endpoint.comma.loo.a24.hi\endcsname{\ensuremath{+46.8}}
\expandafter\def\csname ptwoan@endpoint.comma.loo.a24.lo\endcsname{\ensuremath{+37.8}}
\expandafter\def\csname ptwoan@endpoint.comma.loo.a25\endcsname{\ensuremath{+40.8}}
\expandafter\def\csname ptwoan@endpoint.comma.loo.a25.ci\endcsname{\ensuremath{[+36.8, +44.9]}}
\expandafter\def\csname ptwoan@endpoint.comma.loo.a25.hi\endcsname{\ensuremath{+44.9}}
\expandafter\def\csname ptwoan@endpoint.comma.loo.a25.lo\endcsname{\ensuremath{+36.8}}
\expandafter\def\csname ptwoan@endpoint.comma.loo.amc\endcsname{\ensuremath{+33.3}}
\expandafter\def\csname ptwoan@endpoint.comma.loo.amc.ci\endcsname{\ensuremath{[+29.6, +37.6]}}
\expandafter\def\csname ptwoan@endpoint.comma.loo.amc.hi\endcsname{\ensuremath{+37.6}}
\expandafter\def\csname ptwoan@endpoint.comma.loo.amc.lo\endcsname{\ensuremath{+29.6}}
\expandafter\def\csname ptwoan@endpoint.comma.loo.gsm8k\endcsname{\ensuremath{+36.0}}
\expandafter\def\csname ptwoan@endpoint.comma.loo.gsm8k.ci\endcsname{\ensuremath{[+31.1, +41.4]}}
\expandafter\def\csname ptwoan@endpoint.comma.loo.gsm8k.hi\endcsname{\ensuremath{+41.4}}
\expandafter\def\csname ptwoan@endpoint.comma.loo.gsm8k.lo\endcsname{\ensuremath{+31.1}}
\expandafter\def\csname ptwoan@endpoint.comma.loo.m500\endcsname{\ensuremath{+27.5}}
\expandafter\def\csname ptwoan@endpoint.comma.loo.m500.ci\endcsname{\ensuremath{[+22.8, +32.6]}}
\expandafter\def\csname ptwoan@endpoint.comma.loo.m500.hi\endcsname{\ensuremath{+32.6}}
\expandafter\def\csname ptwoan@endpoint.comma.loo.m500.lo\endcsname{\ensuremath{+22.8}}
\expandafter\def\csname ptwoan@endpoint.comma.math.ot3\endcsname{\ensuremath{+35.9}}
\expandafter\def\csname ptwoan@endpoint.comma.math.ot3.ci\endcsname{\ensuremath{[+31.9, +40.2]}}
\expandafter\def\csname ptwoan@endpoint.comma.math.ot3.hi\endcsname{\ensuremath{+40.2}}
\expandafter\def\csname ptwoan@endpoint.comma.math.ot3.lo\endcsname{\ensuremath{+31.9}}
\expandafter\def\csname ptwoan@endpoint.comma.math.ot3.q\endcsname{\ensuremath{q < 0.001}}
\expandafter\def\csname ptwoan@endpoint.comma.math.sft\endcsname{\ensuremath{+13.7}}
\expandafter\def\csname ptwoan@endpoint.comma.math.sft.ci\endcsname{\ensuremath{[+12.2, +15.4]}}
\expandafter\def\csname ptwoan@endpoint.comma.math.sft.hi\endcsname{\ensuremath{+15.4}}
\expandafter\def\csname ptwoan@endpoint.comma.math.sft.lo\endcsname{\ensuremath{+12.2}}
\expandafter\def\csname ptwoan@endpoint.comma.math.sft.q\endcsname{\ensuremath{q < 0.001}}
\expandafter\def\csname ptwoan@endpoint.comma.math.widening\endcsname{\ensuremath{+22.2}}
\expandafter\def\csname ptwoan@endpoint.comma.math.widening.ci\endcsname{\ensuremath{[+18.5, +26.3]}}
\expandafter\def\csname ptwoan@endpoint.comma.math.widening.hi\endcsname{\ensuremath{+26.3}}
\expandafter\def\csname ptwoan@endpoint.comma.math.widening.lo\endcsname{\ensuremath{+18.5}}
\expandafter\def\csname ptwoan@endpoint.comma.math.widening.q\endcsname{\ensuremath{q < 0.001}}
\expandafter\def\csname ptwoan@endpoint.fineweb.contest.ot3\endcsname{\ensuremath{+24.3}}
\expandafter\def\csname ptwoan@endpoint.fineweb.contest.ot3.ci\endcsname{\ensuremath{[+17.5, +31.1]}}
\expandafter\def\csname ptwoan@endpoint.fineweb.contest.ot3.hi\endcsname{\ensuremath{+31.1}}
\expandafter\def\csname ptwoan@endpoint.fineweb.contest.ot3.lo\endcsname{\ensuremath{+17.5}}
\expandafter\def\csname ptwoan@endpoint.fineweb.contest.ot3.q\endcsname{\ensuremath{q < 0.001}}
\expandafter\def\csname ptwoan@endpoint.fineweb.contest.sft\endcsname{\ensuremath{+2.8}}
\expandafter\def\csname ptwoan@endpoint.fineweb.contest.sft.ci\endcsname{\ensuremath{[+0.6, +5.0]}}
\expandafter\def\csname ptwoan@endpoint.fineweb.contest.sft.hi\endcsname{\ensuremath{+5.0}}
\expandafter\def\csname ptwoan@endpoint.fineweb.contest.sft.lo\endcsname{\ensuremath{+0.6}}
\expandafter\def\csname ptwoan@endpoint.fineweb.contest.sft.q\endcsname{\ensuremath{q = 0.010}}
\expandafter\def\csname ptwoan@endpoint.fineweb.contest.widening\endcsname{\ensuremath{+21.5}}
\expandafter\def\csname ptwoan@endpoint.fineweb.contest.widening.ci\endcsname{\ensuremath{[+15.2, +28.1]}}
\expandafter\def\csname ptwoan@endpoint.fineweb.contest.widening.hi\endcsname{\ensuremath{+28.1}}
\expandafter\def\csname ptwoan@endpoint.fineweb.contest.widening.lo\endcsname{\ensuremath{+15.2}}
\expandafter\def\csname ptwoan@endpoint.fineweb.contest.widening.q\endcsname{\ensuremath{q < 0.001}}
\expandafter\def\csname ptwoan@endpoint.fineweb.if.ot3\endcsname{\ensuremath{+8.7}}
\expandafter\def\csname ptwoan@endpoint.fineweb.if.ot3.ci\endcsname{\ensuremath{[+7.0, +10.4]}}
\expandafter\def\csname ptwoan@endpoint.fineweb.if.ot3.hi\endcsname{\ensuremath{+10.4}}
\expandafter\def\csname ptwoan@endpoint.fineweb.if.ot3.lo\endcsname{\ensuremath{+7.0}}
\expandafter\def\csname ptwoan@endpoint.fineweb.if.ot3.q\endcsname{\ensuremath{q = 0.001}}
\expandafter\def\csname ptwoan@endpoint.fineweb.loo.a24\endcsname{\ensuremath{+43.7}}
\expandafter\def\csname ptwoan@endpoint.fineweb.loo.a24.ci\endcsname{\ensuremath{[+39.1, +48.3]}}
\expandafter\def\csname ptwoan@endpoint.fineweb.loo.a24.hi\endcsname{\ensuremath{+48.3}}
\expandafter\def\csname ptwoan@endpoint.fineweb.loo.a24.lo\endcsname{\ensuremath{+39.1}}
\expandafter\def\csname ptwoan@endpoint.fineweb.loo.a25\endcsname{\ensuremath{+42.3}}
\expandafter\def\csname ptwoan@endpoint.fineweb.loo.a25.ci\endcsname{\ensuremath{[+38.2, +46.6]}}
\expandafter\def\csname ptwoan@endpoint.fineweb.loo.a25.hi\endcsname{\ensuremath{+46.6}}
\expandafter\def\csname ptwoan@endpoint.fineweb.loo.a25.lo\endcsname{\ensuremath{+38.2}}
\expandafter\def\csname ptwoan@endpoint.fineweb.loo.amc\endcsname{\ensuremath{+35.2}}
\expandafter\def\csname ptwoan@endpoint.fineweb.loo.amc.ci\endcsname{\ensuremath{[+31.8, +39.6]}}
\expandafter\def\csname ptwoan@endpoint.fineweb.loo.amc.hi\endcsname{\ensuremath{+39.6}}
\expandafter\def\csname ptwoan@endpoint.fineweb.loo.amc.lo\endcsname{\ensuremath{+31.8}}
\expandafter\def\csname ptwoan@endpoint.fineweb.loo.gsm8k\endcsname{\ensuremath{+35.8}}
\expandafter\def\csname ptwoan@endpoint.fineweb.loo.gsm8k.ci\endcsname{\ensuremath{[+30.6, +41.0]}}
\expandafter\def\csname ptwoan@endpoint.fineweb.loo.gsm8k.hi\endcsname{\ensuremath{+41.0}}
\expandafter\def\csname ptwoan@endpoint.fineweb.loo.gsm8k.lo\endcsname{\ensuremath{+30.6}}
\expandafter\def\csname ptwoan@endpoint.fineweb.loo.m500\endcsname{\ensuremath{+28.9}}
\expandafter\def\csname ptwoan@endpoint.fineweb.loo.m500.ci\endcsname{\ensuremath{[+23.7, +34.2]}}
\expandafter\def\csname ptwoan@endpoint.fineweb.loo.m500.hi\endcsname{\ensuremath{+34.2}}
\expandafter\def\csname ptwoan@endpoint.fineweb.loo.m500.lo\endcsname{\ensuremath{+23.7}}
\expandafter\def\csname ptwoan@endpoint.fineweb.math.ot3\endcsname{\ensuremath{+37.2}}
\expandafter\def\csname ptwoan@endpoint.fineweb.math.ot3.ci\endcsname{\ensuremath{[+33.3, +41.5]}}
\expandafter\def\csname ptwoan@endpoint.fineweb.math.ot3.hi\endcsname{\ensuremath{+41.5}}
\expandafter\def\csname ptwoan@endpoint.fineweb.math.ot3.lo\endcsname{\ensuremath{+33.3}}
\expandafter\def\csname ptwoan@endpoint.fineweb.math.ot3.q\endcsname{\ensuremath{q < 0.001}}
\expandafter\def\csname ptwoan@endpoint.fineweb.math.sft\endcsname{\ensuremath{+15.1}}
\expandafter\def\csname ptwoan@endpoint.fineweb.math.sft.ci\endcsname{\ensuremath{[+13.7, +16.6]}}
\expandafter\def\csname ptwoan@endpoint.fineweb.math.sft.hi\endcsname{\ensuremath{+16.6}}
\expandafter\def\csname ptwoan@endpoint.fineweb.math.sft.lo\endcsname{\ensuremath{+13.7}}
\expandafter\def\csname ptwoan@endpoint.fineweb.math.sft.q\endcsname{\ensuremath{q < 0.001}}
\expandafter\def\csname ptwoan@endpoint.fineweb.math.widening\endcsname{\ensuremath{+22.0}}
\expandafter\def\csname ptwoan@endpoint.fineweb.math.widening.ci\endcsname{\ensuremath{[+18.2, +26.3]}}
\expandafter\def\csname ptwoan@endpoint.fineweb.math.widening.hi\endcsname{\ensuremath{+26.3}}
\expandafter\def\csname ptwoan@endpoint.fineweb.math.widening.lo\endcsname{\ensuremath{+18.2}}
\expandafter\def\csname ptwoan@endpoint.fineweb.math.widening.q\endcsname{\ensuremath{q < 0.001}}
\expandafter\def\csname ptwoan@endpoint.loo.smallest\endcsname{\ensuremath{+8.4}}
\expandafter\def\csname ptwoan@endpoint.loo.smallest.ci\endcsname{\ensuremath{[+4.2, +12.9]}}
\expandafter\def\csname ptwoan@endpoint.loo.smallest.hi\endcsname{\ensuremath{+12.9}}
\expandafter\def\csname ptwoan@endpoint.loo.smallest.lo\endcsname{\ensuremath{+4.2}}
\expandafter\def\csname ptwoan@endpoint.loo.smallest.reference\endcsname{Qwen2.5}
\expandafter\def\csname ptwoan@endpoint.loo.smallest.task\endcsname{MATH500}
\expandafter\def\csname ptwoan@endpoint.matched.contest.ot3.max\endcsname{\ensuremath{+24.8}}
\expandafter\def\csname ptwoan@endpoint.matched.contest.ot3.min\endcsname{\ensuremath{+24.3}}
\expandafter\def\csname ptwoan@endpoint.matched.contest.sft.max\endcsname{\ensuremath{+2.8}}
\expandafter\def\csname ptwoan@endpoint.matched.contest.sft.min\endcsname{\ensuremath{+1.9}}
\expandafter\def\csname ptwoan@endpoint.matched.contest.widening.max\endcsname{\ensuremath{+22.9}}
\expandafter\def\csname ptwoan@endpoint.matched.contest.widening.min\endcsname{\ensuremath{+21.5}}
\expandafter\def\csname ptwoan@endpoint.matched.if.ot3.max\endcsname{\ensuremath{+8.7}}
\expandafter\def\csname ptwoan@endpoint.matched.if.ot3.min\endcsname{\ensuremath{+5.3}}
\expandafter\def\csname ptwoan@endpoint.matched.math.ot3.max\endcsname{\ensuremath{+37.2}}
\expandafter\def\csname ptwoan@endpoint.matched.math.ot3.min\endcsname{\ensuremath{+35.9}}
\expandafter\def\csname ptwoan@endpoint.matched.math.sft.max\endcsname{\ensuremath{+15.1}}
\expandafter\def\csname ptwoan@endpoint.matched.math.sft.min\endcsname{\ensuremath{+13.7}}
\expandafter\def\csname ptwoan@endpoint.matched.math.widening.max\endcsname{\ensuremath{+22.2}}
\expandafter\def\csname ptwoan@endpoint.matched.math.widening.min\endcsname{\ensuremath{+22.0}}
\expandafter\def\csname ptwoan@endpoint.nemotron.contest.ot3\endcsname{\ensuremath{+24.3}}
\expandafter\def\csname ptwoan@endpoint.nemotron.contest.ot3.ci\endcsname{\ensuremath{[+17.6, +31.1]}}
\expandafter\def\csname ptwoan@endpoint.nemotron.contest.ot3.hi\endcsname{\ensuremath{+31.1}}
\expandafter\def\csname ptwoan@endpoint.nemotron.contest.ot3.lo\endcsname{\ensuremath{+17.6}}
\expandafter\def\csname ptwoan@endpoint.nemotron.contest.ot3.q\endcsname{\ensuremath{q < 0.001}}
\expandafter\def\csname ptwoan@endpoint.nemotron.contest.sft\endcsname{\ensuremath{+2.3}}
\expandafter\def\csname ptwoan@endpoint.nemotron.contest.sft.ci\endcsname{\ensuremath{[+0.3, +4.5]}}
\expandafter\def\csname ptwoan@endpoint.nemotron.contest.sft.hi\endcsname{\ensuremath{+4.5}}
\expandafter\def\csname ptwoan@endpoint.nemotron.contest.sft.lo\endcsname{\ensuremath{+0.3}}
\expandafter\def\csname ptwoan@endpoint.nemotron.contest.sft.q\endcsname{\ensuremath{q = 0.032}}
\expandafter\def\csname ptwoan@endpoint.nemotron.contest.widening\endcsname{\ensuremath{+21.9}}
\expandafter\def\csname ptwoan@endpoint.nemotron.contest.widening.ci\endcsname{\ensuremath{[+15.5, +28.9]}}
\expandafter\def\csname ptwoan@endpoint.nemotron.contest.widening.hi\endcsname{\ensuremath{+28.9}}
\expandafter\def\csname ptwoan@endpoint.nemotron.contest.widening.lo\endcsname{\ensuremath{+15.5}}
\expandafter\def\csname ptwoan@endpoint.nemotron.contest.widening.q\endcsname{\ensuremath{q < 0.001}}
\expandafter\def\csname ptwoan@endpoint.nemotron.if.ot3\endcsname{\ensuremath{+7.4}}
\expandafter\def\csname ptwoan@endpoint.nemotron.if.ot3.ci\endcsname{\ensuremath{[+5.6, +9.2]}}
\expandafter\def\csname ptwoan@endpoint.nemotron.if.ot3.hi\endcsname{\ensuremath{+9.2}}
\expandafter\def\csname ptwoan@endpoint.nemotron.if.ot3.lo\endcsname{\ensuremath{+5.6}}
\expandafter\def\csname ptwoan@endpoint.nemotron.if.ot3.q\endcsname{\ensuremath{q = 0.001}}
\expandafter\def\csname ptwoan@endpoint.nemotron.loo.a24\endcsname{\ensuremath{+43.5}}
\expandafter\def\csname ptwoan@endpoint.nemotron.loo.a24.ci\endcsname{\ensuremath{[+38.9, +48.4]}}
\expandafter\def\csname ptwoan@endpoint.nemotron.loo.a24.hi\endcsname{\ensuremath{+48.4}}
\expandafter\def\csname ptwoan@endpoint.nemotron.loo.a24.lo\endcsname{\ensuremath{+38.9}}
\expandafter\def\csname ptwoan@endpoint.nemotron.loo.a25\endcsname{\ensuremath{+42.1}}
\expandafter\def\csname ptwoan@endpoint.nemotron.loo.a25.ci\endcsname{\ensuremath{[+38.0, +46.3]}}
\expandafter\def\csname ptwoan@endpoint.nemotron.loo.a25.hi\endcsname{\ensuremath{+46.3}}
\expandafter\def\csname ptwoan@endpoint.nemotron.loo.a25.lo\endcsname{\ensuremath{+38.0}}
\expandafter\def\csname ptwoan@endpoint.nemotron.loo.amc\endcsname{\ensuremath{+35.0}}
\expandafter\def\csname ptwoan@endpoint.nemotron.loo.amc.ci\endcsname{\ensuremath{[+31.3, +39.4]}}
\expandafter\def\csname ptwoan@endpoint.nemotron.loo.amc.hi\endcsname{\ensuremath{+39.4}}
\expandafter\def\csname ptwoan@endpoint.nemotron.loo.amc.lo\endcsname{\ensuremath{+31.3}}
\expandafter\def\csname ptwoan@endpoint.nemotron.loo.gsm8k\endcsname{\ensuremath{+35.6}}
\expandafter\def\csname ptwoan@endpoint.nemotron.loo.gsm8k.ci\endcsname{\ensuremath{[+30.4, +40.9]}}
\expandafter\def\csname ptwoan@endpoint.nemotron.loo.gsm8k.hi\endcsname{\ensuremath{+40.9}}
\expandafter\def\csname ptwoan@endpoint.nemotron.loo.gsm8k.lo\endcsname{\ensuremath{+30.4}}
\expandafter\def\csname ptwoan@endpoint.nemotron.loo.m500\endcsname{\ensuremath{+28.9}}
\expandafter\def\csname ptwoan@endpoint.nemotron.loo.m500.ci\endcsname{\ensuremath{[+23.8, +34.3]}}
\expandafter\def\csname ptwoan@endpoint.nemotron.loo.m500.hi\endcsname{\ensuremath{+34.3}}
\expandafter\def\csname ptwoan@endpoint.nemotron.loo.m500.lo\endcsname{\ensuremath{+23.8}}
\expandafter\def\csname ptwoan@endpoint.nemotron.math.ot3\endcsname{\ensuremath{+37.0}}
\expandafter\def\csname ptwoan@endpoint.nemotron.math.ot3.ci\endcsname{\ensuremath{[+32.8, +41.1]}}
\expandafter\def\csname ptwoan@endpoint.nemotron.math.ot3.hi\endcsname{\ensuremath{+41.1}}
\expandafter\def\csname ptwoan@endpoint.nemotron.math.ot3.lo\endcsname{\ensuremath{+32.8}}
\expandafter\def\csname ptwoan@endpoint.nemotron.math.ot3.q\endcsname{\ensuremath{q < 0.001}}
\expandafter\def\csname ptwoan@endpoint.nemotron.math.sft\endcsname{\ensuremath{+14.9}}
\expandafter\def\csname ptwoan@endpoint.nemotron.math.sft.ci\endcsname{\ensuremath{[+13.5, +16.3]}}
\expandafter\def\csname ptwoan@endpoint.nemotron.math.sft.hi\endcsname{\ensuremath{+16.3}}
\expandafter\def\csname ptwoan@endpoint.nemotron.math.sft.lo\endcsname{\ensuremath{+13.5}}
\expandafter\def\csname ptwoan@endpoint.nemotron.math.sft.q\endcsname{\ensuremath{q < 0.001}}
\expandafter\def\csname ptwoan@endpoint.nemotron.math.widening\endcsname{\ensuremath{+22.1}}
\expandafter\def\csname ptwoan@endpoint.nemotron.math.widening.ci\endcsname{\ensuremath{[+18.3, +26.5]}}
\expandafter\def\csname ptwoan@endpoint.nemotron.math.widening.hi\endcsname{\ensuremath{+26.5}}
\expandafter\def\csname ptwoan@endpoint.nemotron.math.widening.lo\endcsname{\ensuremath{+18.3}}
\expandafter\def\csname ptwoan@endpoint.nemotron.math.widening.q\endcsname{\ensuremath{q < 0.001}}
\expandafter\def\csname ptwoan@endpoint.qwen25.contest.ot3\endcsname{\ensuremath{+14.1}}
\expandafter\def\csname ptwoan@endpoint.qwen25.contest.ot3.ci\endcsname{\ensuremath{[+8.6, +19.8]}}
\expandafter\def\csname ptwoan@endpoint.qwen25.contest.ot3.hi\endcsname{\ensuremath{+19.8}}
\expandafter\def\csname ptwoan@endpoint.qwen25.contest.ot3.lo\endcsname{\ensuremath{+8.6}}
\expandafter\def\csname ptwoan@endpoint.qwen25.contest.ot3.q\endcsname{\ensuremath{q < 0.001}}
\expandafter\def\csname ptwoan@endpoint.qwen25.contest.sft\endcsname{\ensuremath{+0.9}}
\expandafter\def\csname ptwoan@endpoint.qwen25.contest.sft.ci\endcsname{\ensuremath{[-1.4, +3.1]}}
\expandafter\def\csname ptwoan@endpoint.qwen25.contest.sft.hi\endcsname{\ensuremath{+3.1}}
\expandafter\def\csname ptwoan@endpoint.qwen25.contest.sft.lo\endcsname{\ensuremath{-1.4}}
\expandafter\def\csname ptwoan@endpoint.qwen25.contest.sft.q\endcsname{\ensuremath{q = 0.424}}
\expandafter\def\csname ptwoan@endpoint.qwen25.contest.widening\endcsname{\ensuremath{+13.1}}
\expandafter\def\csname ptwoan@endpoint.qwen25.contest.widening.ci\endcsname{\ensuremath{[+7.1, +19.7]}}
\expandafter\def\csname ptwoan@endpoint.qwen25.contest.widening.hi\endcsname{\ensuremath{+19.7}}
\expandafter\def\csname ptwoan@endpoint.qwen25.contest.widening.lo\endcsname{\ensuremath{+7.1}}
\expandafter\def\csname ptwoan@endpoint.qwen25.contest.widening.q\endcsname{\ensuremath{q < 0.001}}
\expandafter\def\csname ptwoan@endpoint.qwen25.if.ot3\endcsname{\ensuremath{+1.5}}
\expandafter\def\csname ptwoan@endpoint.qwen25.if.ot3.ci\endcsname{\ensuremath{[-0.3, +3.4]}}
\expandafter\def\csname ptwoan@endpoint.qwen25.if.ot3.hi\endcsname{\ensuremath{+3.4}}
\expandafter\def\csname ptwoan@endpoint.qwen25.if.ot3.lo\endcsname{\ensuremath{-0.3}}
\expandafter\def\csname ptwoan@endpoint.qwen25.if.ot3.q\endcsname{\ensuremath{q = 0.141}}
\expandafter\def\csname ptwoan@endpoint.qwen25.loo.a24\endcsname{\ensuremath{+13.3}}
\expandafter\def\csname ptwoan@endpoint.qwen25.loo.a24.ci\endcsname{\ensuremath{[+9.3, +17.4]}}
\expandafter\def\csname ptwoan@endpoint.qwen25.loo.a24.hi\endcsname{\ensuremath{+17.4}}
\expandafter\def\csname ptwoan@endpoint.qwen25.loo.a24.lo\endcsname{\ensuremath{+9.3}}
\expandafter\def\csname ptwoan@endpoint.qwen25.loo.a25\endcsname{\ensuremath{+11.0}}
\expandafter\def\csname ptwoan@endpoint.qwen25.loo.a25.ci\endcsname{\ensuremath{[+7.7, +14.7]}}
\expandafter\def\csname ptwoan@endpoint.qwen25.loo.a25.hi\endcsname{\ensuremath{+14.7}}
\expandafter\def\csname ptwoan@endpoint.qwen25.loo.a25.lo\endcsname{\ensuremath{+7.7}}
\expandafter\def\csname ptwoan@endpoint.qwen25.loo.amc\endcsname{\ensuremath{+9.9}}
\expandafter\def\csname ptwoan@endpoint.qwen25.loo.amc.ci\endcsname{\ensuremath{[+6.4, +13.6]}}
\expandafter\def\csname ptwoan@endpoint.qwen25.loo.amc.hi\endcsname{\ensuremath{+13.6}}
\expandafter\def\csname ptwoan@endpoint.qwen25.loo.amc.lo\endcsname{\ensuremath{+6.4}}
\expandafter\def\csname ptwoan@endpoint.qwen25.loo.gsm8k\endcsname{\ensuremath{+17.1}}
\expandafter\def\csname ptwoan@endpoint.qwen25.loo.gsm8k.ci\endcsname{\ensuremath{[+12.9, +21.6]}}
\expandafter\def\csname ptwoan@endpoint.qwen25.loo.gsm8k.hi\endcsname{\ensuremath{+21.6}}
\expandafter\def\csname ptwoan@endpoint.qwen25.loo.gsm8k.lo\endcsname{\ensuremath{+12.9}}
\expandafter\def\csname ptwoan@endpoint.qwen25.loo.m500\endcsname{\ensuremath{+8.4}}
\expandafter\def\csname ptwoan@endpoint.qwen25.loo.m500.ci\endcsname{\ensuremath{[+4.2, +12.9]}}
\expandafter\def\csname ptwoan@endpoint.qwen25.loo.m500.hi\endcsname{\ensuremath{+12.9}}
\expandafter\def\csname ptwoan@endpoint.qwen25.loo.m500.lo\endcsname{\ensuremath{+4.2}}
\expandafter\def\csname ptwoan@endpoint.qwen25.math.ot3\endcsname{\ensuremath{+11.9}}
\expandafter\def\csname ptwoan@endpoint.qwen25.math.ot3.ci\endcsname{\ensuremath{[+8.7, +15.6]}}
\expandafter\def\csname ptwoan@endpoint.qwen25.math.ot3.hi\endcsname{\ensuremath{+15.6}}
\expandafter\def\csname ptwoan@endpoint.qwen25.math.ot3.lo\endcsname{\ensuremath{+8.7}}
\expandafter\def\csname ptwoan@endpoint.qwen25.math.ot3.q\endcsname{\ensuremath{q < 0.001}}
\expandafter\def\csname ptwoan@endpoint.qwen25.math.sft\endcsname{\ensuremath{+0.4}}
\expandafter\def\csname ptwoan@endpoint.qwen25.math.sft.ci\endcsname{\ensuremath{[-1.1, +2.0]}}
\expandafter\def\csname ptwoan@endpoint.qwen25.math.sft.hi\endcsname{\ensuremath{+2.0}}
\expandafter\def\csname ptwoan@endpoint.qwen25.math.sft.lo\endcsname{\ensuremath{-1.1}}
\expandafter\def\csname ptwoan@endpoint.qwen25.math.sft.q\endcsname{\ensuremath{q = 0.605}}
\expandafter\def\csname ptwoan@endpoint.qwen25.math.widening\endcsname{\ensuremath{+11.5}}
\expandafter\def\csname ptwoan@endpoint.qwen25.math.widening.ci\endcsname{\ensuremath{[+7.6, +15.7]}}
\expandafter\def\csname ptwoan@endpoint.qwen25.math.widening.hi\endcsname{\ensuremath{+15.7}}
\expandafter\def\csname ptwoan@endpoint.qwen25.math.widening.lo\endcsname{\ensuremath{+7.6}}
\expandafter\def\csname ptwoan@endpoint.qwen25.math.widening.q\endcsname{\ensuremath{q < 0.001}}
\expandafter\def\csname ptwoan@endpoint.qwen3.contest.ot3\endcsname{\ensuremath{+24.3}}
\expandafter\def\csname ptwoan@endpoint.qwen3.contest.ot3.ci\endcsname{\ensuremath{[+18.3, +31.0]}}
\expandafter\def\csname ptwoan@endpoint.qwen3.contest.ot3.hi\endcsname{\ensuremath{+31.0}}
\expandafter\def\csname ptwoan@endpoint.qwen3.contest.ot3.lo\endcsname{\ensuremath{+18.3}}
\expandafter\def\csname ptwoan@endpoint.qwen3.contest.ot3.q\endcsname{\ensuremath{q < 0.001}}
\expandafter\def\csname ptwoan@endpoint.qwen3.contest.sft\endcsname{\ensuremath{-1.4}}
\expandafter\def\csname ptwoan@endpoint.qwen3.contest.sft.ci\endcsname{\ensuremath{[-3.8, +1.1]}}
\expandafter\def\csname ptwoan@endpoint.qwen3.contest.sft.hi\endcsname{\ensuremath{+1.1}}
\expandafter\def\csname ptwoan@endpoint.qwen3.contest.sft.lo\endcsname{\ensuremath{-3.8}}
\expandafter\def\csname ptwoan@endpoint.qwen3.contest.sft.q\endcsname{\ensuremath{q = 0.275}}
\expandafter\def\csname ptwoan@endpoint.qwen3.contest.widening\endcsname{\ensuremath{+25.6}}
\expandafter\def\csname ptwoan@endpoint.qwen3.contest.widening.ci\endcsname{\ensuremath{[+19.0, +33.1]}}
\expandafter\def\csname ptwoan@endpoint.qwen3.contest.widening.hi\endcsname{\ensuremath{+33.1}}
\expandafter\def\csname ptwoan@endpoint.qwen3.contest.widening.lo\endcsname{\ensuremath{+19.0}}
\expandafter\def\csname ptwoan@endpoint.qwen3.contest.widening.q\endcsname{\ensuremath{q < 0.001}}
\expandafter\def\csname ptwoan@endpoint.qwen3.if.ot3\endcsname{\ensuremath{+3.3}}
\expandafter\def\csname ptwoan@endpoint.qwen3.if.ot3.ci\endcsname{\ensuremath{[+0.7, +5.9]}}
\expandafter\def\csname ptwoan@endpoint.qwen3.if.ot3.hi\endcsname{\ensuremath{+5.9}}
\expandafter\def\csname ptwoan@endpoint.qwen3.if.ot3.lo\endcsname{\ensuremath{+0.7}}
\expandafter\def\csname ptwoan@endpoint.qwen3.if.ot3.q\endcsname{\ensuremath{q = 0.026}}
\expandafter\def\csname ptwoan@endpoint.qwen3.loo.a24\endcsname{\ensuremath{+36.3}}
\expandafter\def\csname ptwoan@endpoint.qwen3.loo.a24.ci\endcsname{\ensuremath{[+31.6, +40.8]}}
\expandafter\def\csname ptwoan@endpoint.qwen3.loo.a24.hi\endcsname{\ensuremath{+40.8}}
\expandafter\def\csname ptwoan@endpoint.qwen3.loo.a24.lo\endcsname{\ensuremath{+31.6}}
\expandafter\def\csname ptwoan@endpoint.qwen3.loo.a25\endcsname{\ensuremath{+34.9}}
\expandafter\def\csname ptwoan@endpoint.qwen3.loo.a25.ci\endcsname{\ensuremath{[+31.0, +39.1]}}
\expandafter\def\csname ptwoan@endpoint.qwen3.loo.a25.hi\endcsname{\ensuremath{+39.1}}
\expandafter\def\csname ptwoan@endpoint.qwen3.loo.a25.lo\endcsname{\ensuremath{+31.0}}
\expandafter\def\csname ptwoan@endpoint.qwen3.loo.amc\endcsname{\ensuremath{+27.8}}
\expandafter\def\csname ptwoan@endpoint.qwen3.loo.amc.ci\endcsname{\ensuremath{[+24.1, +31.7]}}
\expandafter\def\csname ptwoan@endpoint.qwen3.loo.amc.hi\endcsname{\ensuremath{+31.7}}
\expandafter\def\csname ptwoan@endpoint.qwen3.loo.amc.lo\endcsname{\ensuremath{+24.1}}
\expandafter\def\csname ptwoan@endpoint.qwen3.loo.gsm8k\endcsname{\ensuremath{+33.2}}
\expandafter\def\csname ptwoan@endpoint.qwen3.loo.gsm8k.ci\endcsname{\ensuremath{[+28.1, +38.4]}}
\expandafter\def\csname ptwoan@endpoint.qwen3.loo.gsm8k.hi\endcsname{\ensuremath{+38.4}}
\expandafter\def\csname ptwoan@endpoint.qwen3.loo.gsm8k.lo\endcsname{\ensuremath{+28.1}}
\expandafter\def\csname ptwoan@endpoint.qwen3.loo.m500\endcsname{\ensuremath{+24.0}}
\expandafter\def\csname ptwoan@endpoint.qwen3.loo.m500.ci\endcsname{\ensuremath{[+19.2, +29.1]}}
\expandafter\def\csname ptwoan@endpoint.qwen3.loo.m500.hi\endcsname{\ensuremath{+29.1}}
\expandafter\def\csname ptwoan@endpoint.qwen3.loo.m500.lo\endcsname{\ensuremath{+19.2}}
\expandafter\def\csname ptwoan@endpoint.qwen3.math.ot3\endcsname{\ensuremath{+31.2}}
\expandafter\def\csname ptwoan@endpoint.qwen3.math.ot3.ci\endcsname{\ensuremath{[+27.3, +35.4]}}
\expandafter\def\csname ptwoan@endpoint.qwen3.math.ot3.hi\endcsname{\ensuremath{+35.4}}
\expandafter\def\csname ptwoan@endpoint.qwen3.math.ot3.lo\endcsname{\ensuremath{+27.3}}
\expandafter\def\csname ptwoan@endpoint.qwen3.math.ot3.q\endcsname{\ensuremath{q < 0.001}}
\expandafter\def\csname ptwoan@endpoint.qwen3.math.sft\endcsname{\ensuremath{-3.6}}
\expandafter\def\csname ptwoan@endpoint.qwen3.math.sft.ci\endcsname{\ensuremath{[-5.2, -2.0]}}
\expandafter\def\csname ptwoan@endpoint.qwen3.math.sft.hi\endcsname{\ensuremath{-2.0}}
\expandafter\def\csname ptwoan@endpoint.qwen3.math.sft.lo\endcsname{\ensuremath{-5.2}}
\expandafter\def\csname ptwoan@endpoint.qwen3.math.sft.q\endcsname{\ensuremath{q < 0.001}}
\expandafter\def\csname ptwoan@endpoint.qwen3.math.widening\endcsname{\ensuremath{+34.9}}
\expandafter\def\csname ptwoan@endpoint.qwen3.math.widening.ci\endcsname{\ensuremath{[+30.5, +39.2]}}
\expandafter\def\csname ptwoan@endpoint.qwen3.math.widening.hi\endcsname{\ensuremath{+39.2}}
\expandafter\def\csname ptwoan@endpoint.qwen3.math.widening.lo\endcsname{\ensuremath{+30.5}}
\expandafter\def\csname ptwoan@endpoint.qwen3.math.widening.q\endcsname{\ensuremath{q < 0.001}}
\expandafter\def\csname ptwoan@endpoint.smollm.contest.ot3\endcsname{\ensuremath{+24.3}}
\expandafter\def\csname ptwoan@endpoint.smollm.contest.ot3.ci\endcsname{\ensuremath{[+17.3, +31.3]}}
\expandafter\def\csname ptwoan@endpoint.smollm.contest.ot3.hi\endcsname{\ensuremath{+31.3}}
\expandafter\def\csname ptwoan@endpoint.smollm.contest.ot3.lo\endcsname{\ensuremath{+17.3}}
\expandafter\def\csname ptwoan@endpoint.smollm.contest.ot3.q\endcsname{\ensuremath{q < 0.001}}
\expandafter\def\csname ptwoan@endpoint.smollm.contest.sft\endcsname{\ensuremath{+2.6}}
\expandafter\def\csname ptwoan@endpoint.smollm.contest.sft.ci\endcsname{\ensuremath{[+0.6, +4.8]}}
\expandafter\def\csname ptwoan@endpoint.smollm.contest.sft.hi\endcsname{\ensuremath{+4.8}}
\expandafter\def\csname ptwoan@endpoint.smollm.contest.sft.lo\endcsname{\ensuremath{+0.6}}
\expandafter\def\csname ptwoan@endpoint.smollm.contest.sft.q\endcsname{\ensuremath{q = 0.010}}
\expandafter\def\csname ptwoan@endpoint.smollm.contest.widening\endcsname{\ensuremath{+21.7}}
\expandafter\def\csname ptwoan@endpoint.smollm.contest.widening.ci\endcsname{\ensuremath{[+15.4, +28.3]}}
\expandafter\def\csname ptwoan@endpoint.smollm.contest.widening.hi\endcsname{\ensuremath{+28.3}}
\expandafter\def\csname ptwoan@endpoint.smollm.contest.widening.lo\endcsname{\ensuremath{+15.4}}
\expandafter\def\csname ptwoan@endpoint.smollm.contest.widening.q\endcsname{\ensuremath{q < 0.001}}
\expandafter\def\csname ptwoan@endpoint.smollm.if.ot3\endcsname{\ensuremath{+0.4}}
\expandafter\def\csname ptwoan@endpoint.smollm.if.ot3.ci\endcsname{\ensuremath{[-2.7, +3.6]}}
\expandafter\def\csname ptwoan@endpoint.smollm.if.ot3.hi\endcsname{\ensuremath{+3.6}}
\expandafter\def\csname ptwoan@endpoint.smollm.if.ot3.lo\endcsname{\ensuremath{-2.7}}
\expandafter\def\csname ptwoan@endpoint.smollm.if.ot3.q\endcsname{\ensuremath{q = 0.713}}
\expandafter\def\csname ptwoan@endpoint.smollm.loo.a24\endcsname{\ensuremath{+38.0}}
\expandafter\def\csname ptwoan@endpoint.smollm.loo.a24.ci\endcsname{\ensuremath{[+33.2, +42.8]}}
\expandafter\def\csname ptwoan@endpoint.smollm.loo.a24.hi\endcsname{\ensuremath{+42.8}}
\expandafter\def\csname ptwoan@endpoint.smollm.loo.a24.lo\endcsname{\ensuremath{+33.2}}
\expandafter\def\csname ptwoan@endpoint.smollm.loo.a25\endcsname{\ensuremath{+36.6}}
\expandafter\def\csname ptwoan@endpoint.smollm.loo.a25.ci\endcsname{\ensuremath{[+32.5, +41.0]}}
\expandafter\def\csname ptwoan@endpoint.smollm.loo.a25.hi\endcsname{\ensuremath{+41.0}}
\expandafter\def\csname ptwoan@endpoint.smollm.loo.a25.lo\endcsname{\ensuremath{+32.5}}
\expandafter\def\csname ptwoan@endpoint.smollm.loo.amc\endcsname{\ensuremath{+29.5}}
\expandafter\def\csname ptwoan@endpoint.smollm.loo.amc.ci\endcsname{\ensuremath{[+26.0, +33.8]}}
\expandafter\def\csname ptwoan@endpoint.smollm.loo.amc.hi\endcsname{\ensuremath{+33.8}}
\expandafter\def\csname ptwoan@endpoint.smollm.loo.amc.lo\endcsname{\ensuremath{+26.0}}
\expandafter\def\csname ptwoan@endpoint.smollm.loo.gsm8k\endcsname{\ensuremath{+34.3}}
\expandafter\def\csname ptwoan@endpoint.smollm.loo.gsm8k.ci\endcsname{\ensuremath{[+29.3, +39.7]}}
\expandafter\def\csname ptwoan@endpoint.smollm.loo.gsm8k.hi\endcsname{\ensuremath{+39.7}}
\expandafter\def\csname ptwoan@endpoint.smollm.loo.gsm8k.lo\endcsname{\ensuremath{+29.3}}
\expandafter\def\csname ptwoan@endpoint.smollm.loo.m500\endcsname{\ensuremath{+24.7}}
\expandafter\def\csname ptwoan@endpoint.smollm.loo.m500.ci\endcsname{\ensuremath{[+19.8, +29.9]}}
\expandafter\def\csname ptwoan@endpoint.smollm.loo.m500.hi\endcsname{\ensuremath{+29.9}}
\expandafter\def\csname ptwoan@endpoint.smollm.loo.m500.lo\endcsname{\ensuremath{+19.8}}
\expandafter\def\csname ptwoan@endpoint.smollm.math.ot3\endcsname{\ensuremath{+32.6}}
\expandafter\def\csname ptwoan@endpoint.smollm.math.ot3.ci\endcsname{\ensuremath{[+28.6, +36.8]}}
\expandafter\def\csname ptwoan@endpoint.smollm.math.ot3.hi\endcsname{\ensuremath{+36.8}}
\expandafter\def\csname ptwoan@endpoint.smollm.math.ot3.lo\endcsname{\ensuremath{+28.6}}
\expandafter\def\csname ptwoan@endpoint.smollm.math.ot3.q\endcsname{\ensuremath{q < 0.001}}
\expandafter\def\csname ptwoan@endpoint.smollm.math.sft\endcsname{\ensuremath{+10.1}}
\expandafter\def\csname ptwoan@endpoint.smollm.math.sft.ci\endcsname{\ensuremath{[+8.8, +11.6]}}
\expandafter\def\csname ptwoan@endpoint.smollm.math.sft.hi\endcsname{\ensuremath{+11.6}}
\expandafter\def\csname ptwoan@endpoint.smollm.math.sft.lo\endcsname{\ensuremath{+8.8}}
\expandafter\def\csname ptwoan@endpoint.smollm.math.sft.q\endcsname{\ensuremath{q < 0.001}}
\expandafter\def\csname ptwoan@endpoint.smollm.math.widening\endcsname{\ensuremath{+22.5}}
\expandafter\def\csname ptwoan@endpoint.smollm.math.widening.ci\endcsname{\ensuremath{[+18.6, +26.7]}}
\expandafter\def\csname ptwoan@endpoint.smollm.math.widening.hi\endcsname{\ensuremath{+26.7}}
\expandafter\def\csname ptwoan@endpoint.smollm.math.widening.lo\endcsname{\ensuremath{+18.6}}
\expandafter\def\csname ptwoan@endpoint.smollm.math.widening.q\endcsname{\ensuremath{q < 0.001}}
\expandafter\def\csname ptwoan@exclusion.difference.avg\endcsname{\ensuremath{+5.9}}
\expandafter\def\csname ptwoan@exclusion.difference.avg.ci\endcsname{\ensuremath{[+2.2, +9.9]}}
\expandafter\def\csname ptwoan@exclusion.difference.avg.hi\endcsname{\ensuremath{+9.9}}
\expandafter\def\csname ptwoan@exclusion.difference.avg.lo\endcsname{\ensuremath{+2.2}}
\expandafter\def\csname ptwoan@exclusion.difference.avg.q\endcsname{\ensuremath{q = 0.002}}
\expandafter\def\csname ptwoan@exclusion.difference.m500\endcsname{\ensuremath{+14.5}}
\expandafter\def\csname ptwoan@exclusion.difference.m500.ci\endcsname{\ensuremath{[+10.9, +18.4]}}
\expandafter\def\csname ptwoan@exclusion.difference.m500.hi\endcsname{\ensuremath{+18.4}}
\expandafter\def\csname ptwoan@exclusion.difference.m500.lo\endcsname{\ensuremath{+10.9}}
\expandafter\def\csname ptwoan@exclusion.difference.m500.q\endcsname{\ensuremath{q < 0.001}}
\expandafter\def\csname ptwoan@exclusion.with-ot3.avg\endcsname{\ensuremath{+7.6}}
\expandafter\def\csname ptwoan@exclusion.with-ot3.avg.ci\endcsname{\ensuremath{[+5.2, +10.0]}}
\expandafter\def\csname ptwoan@exclusion.with-ot3.avg.hi\endcsname{\ensuremath{+10.0}}
\expandafter\def\csname ptwoan@exclusion.with-ot3.avg.lo\endcsname{\ensuremath{+5.2}}
\expandafter\def\csname ptwoan@exclusion.with-ot3.avg.q\endcsname{\ensuremath{q < 0.001}}
\expandafter\def\csname ptwoan@exclusion.with-ot3.m500\endcsname{\ensuremath{+23.3}}
\expandafter\def\csname ptwoan@exclusion.with-ot3.m500.ci\endcsname{\ensuremath{[+20.3, +26.0]}}
\expandafter\def\csname ptwoan@exclusion.with-ot3.m500.hi\endcsname{\ensuremath{+26.0}}
\expandafter\def\csname ptwoan@exclusion.with-ot3.m500.lo\endcsname{\ensuremath{+20.3}}
\expandafter\def\csname ptwoan@exclusion.with-ot3.m500.q\endcsname{\ensuremath{q < 0.001}}
\expandafter\def\csname ptwoan@exclusion.without-ot3.avg\endcsname{\ensuremath{+1.7}}
\expandafter\def\csname ptwoan@exclusion.without-ot3.avg.ci\endcsname{\ensuremath{[-0.2, +3.6]}}
\expandafter\def\csname ptwoan@exclusion.without-ot3.avg.hi\endcsname{\ensuremath{+3.6}}
\expandafter\def\csname ptwoan@exclusion.without-ot3.avg.lo\endcsname{\ensuremath{-0.2}}
\expandafter\def\csname ptwoan@exclusion.without-ot3.avg.q\endcsname{\ensuremath{q = 0.081}}
\expandafter\def\csname ptwoan@exclusion.without-ot3.m500\endcsname{\ensuremath{+8.7}}
\expandafter\def\csname ptwoan@exclusion.without-ot3.m500.ci\endcsname{\ensuremath{[+6.0, +11.6]}}
\expandafter\def\csname ptwoan@exclusion.without-ot3.m500.hi\endcsname{\ensuremath{+11.6}}
\expandafter\def\csname ptwoan@exclusion.without-ot3.m500.lo\endcsname{\ensuremath{+6.0}}
\expandafter\def\csname ptwoan@exclusion.without-ot3.m500.q\endcsname{\ensuremath{q < 0.001}}
\expandafter\def\csname ptwoan@fineweb.sft-ar.change.code\endcsname{\ensuremath{-0.6}}
\expandafter\def\csname ptwoan@fineweb.sft-ar.change.code.ci\endcsname{\ensuremath{[-2.0, +0.9]}}
\expandafter\def\csname ptwoan@fineweb.sft-ar.change.code.hi\endcsname{\ensuremath{+0.9}}
\expandafter\def\csname ptwoan@fineweb.sft-ar.change.code.lo\endcsname{\ensuremath{-2.0}}
\expandafter\def\csname ptwoan@fineweb.sft-ar.change.code.q\endcsname{\ensuremath{q = 0.554}}
\expandafter\def\csname ptwoan@fineweb.sft-ar.change.if\endcsname{\ensuremath{-5.2}}
\expandafter\def\csname ptwoan@fineweb.sft-ar.change.if.ci\endcsname{\ensuremath{[-8.5, -2.1]}}
\expandafter\def\csname ptwoan@fineweb.sft-ar.change.if.hi\endcsname{\ensuremath{-2.1}}
\expandafter\def\csname ptwoan@fineweb.sft-ar.change.if.lo\endcsname{\ensuremath{-8.5}}
\expandafter\def\csname ptwoan@fineweb.sft-ar.change.if.q\endcsname{\ensuremath{q = 0.006}}
\expandafter\def\csname ptwoan@fineweb.sft-ar.change.math\endcsname{\ensuremath{-0.1}}
\expandafter\def\csname ptwoan@fineweb.sft-ar.change.math.ci\endcsname{\ensuremath{[-0.7, +0.3]}}
\expandafter\def\csname ptwoan@fineweb.sft-ar.change.math.hi\endcsname{\ensuremath{+0.3}}
\expandafter\def\csname ptwoan@fineweb.sft-ar.change.math.lo\endcsname{\ensuremath{-0.7}}
\expandafter\def\csname ptwoan@fineweb.sft-ar.change.math.q\endcsname{\ensuremath{q = 0.819}}
\expandafter\def\csname ptwoan@fineweb.sft-ar.change.nonmath\endcsname{\ensuremath{-1.3}}
\expandafter\def\csname ptwoan@fineweb.sft-ar.change.nonmath.ci\endcsname{\ensuremath{[-2.9, +0.1]}}
\expandafter\def\csname ptwoan@fineweb.sft-ar.change.nonmath.hi\endcsname{\ensuremath{+0.1}}
\expandafter\def\csname ptwoan@fineweb.sft-ar.change.nonmath.lo\endcsname{\ensuremath{-2.9}}
\expandafter\def\csname ptwoan@fineweb.sft-ar.change.nonmath.q\endcsname{\ensuremath{q = 0.112}}
\expandafter\def\csname ptwoan@fineweb.sft-ar.change.sci\endcsname{\ensuremath{-0.5}}
\expandafter\def\csname ptwoan@fineweb.sft-ar.change.sci.ci\endcsname{\ensuremath{[-3.8, +2.8]}}
\expandafter\def\csname ptwoan@fineweb.sft-ar.change.sci.hi\endcsname{\ensuremath{+2.8}}
\expandafter\def\csname ptwoan@fineweb.sft-ar.change.sci.lo\endcsname{\ensuremath{-3.8}}
\expandafter\def\csname ptwoan@fineweb.sft-ar.change.sci.q\endcsname{\ensuremath{q = 0.877}}
\expandafter\def\csname ptwoan@fineweb.sft-ar.cutoff.a24\endcsname{0.0}
\expandafter\def\csname ptwoan@fineweb.sft-ar.cutoff.a25\endcsname{0.0}
\expandafter\def\csname ptwoan@fineweb.sft-ar.cutoff.amc\endcsname{0.0}
\expandafter\def\csname ptwoan@fineweb.sft-ar.cutoff.gpqa\endcsname{0.0}
\expandafter\def\csname ptwoan@fineweb.sft-ar.cutoff.gsm8k\endcsname{2.9}
\expandafter\def\csname ptwoan@fineweb.sft-ar.cutoff.he\endcsname{31.7}
\expandafter\def\csname ptwoan@fineweb.sft-ar.cutoff.ife\endcsname{38.9}
\expandafter\def\csname ptwoan@fineweb.sft-ar.cutoff.jee\endcsname{0.0}
\expandafter\def\csname ptwoan@fineweb.sft-ar.cutoff.lcb\endcsname{63.1}
\expandafter\def\csname ptwoan@fineweb.sft-ar.cutoff.m500\endcsname{0.0}
\expandafter\def\csname ptwoan@fineweb.sft-ar.cutoff.mbpp\endcsname{23.1}
\expandafter\def\csname ptwoan@fineweb.sft-ar.noanswer.a24\endcsname{26.7}
\expandafter\def\csname ptwoan@fineweb.sft-ar.noanswer.a25\endcsname{67.8}
\expandafter\def\csname ptwoan@fineweb.sft-ar.noanswer.amc\endcsname{32.5}
\expandafter\def\csname ptwoan@fineweb.sft-ar.noanswer.jee\endcsname{25.9}
\expandafter\def\csname ptwoan@fineweb.sft-ar.noanswer.m500\endcsname{22.5}
\expandafter\def\csname ptwoan@fineweb.sft-ar.nocode.he\endcsname{9.3}
\expandafter\def\csname ptwoan@fineweb.sft-ar.nocode.lcb\endcsname{43.7}
\expandafter\def\csname ptwoan@fineweb.sft-ar.nocode.mbpp\endcsname{5.6}
\expandafter\def\csname ptwoan@fineweb.sft-nc.change.code\endcsname{\ensuremath{-0.8}}
\expandafter\def\csname ptwoan@fineweb.sft-nc.change.code.ci\endcsname{\ensuremath{[-2.1, +0.4]}}
\expandafter\def\csname ptwoan@fineweb.sft-nc.change.code.hi\endcsname{\ensuremath{+0.4}}
\expandafter\def\csname ptwoan@fineweb.sft-nc.change.code.lo\endcsname{\ensuremath{-2.1}}
\expandafter\def\csname ptwoan@fineweb.sft-nc.change.code.q\endcsname{\ensuremath{q = 0.280}}
\expandafter\def\csname ptwoan@fineweb.sft-nc.change.if\endcsname{\ensuremath{-4.0}}
\expandafter\def\csname ptwoan@fineweb.sft-nc.change.if.ci\endcsname{\ensuremath{[-7.2, -0.9]}}
\expandafter\def\csname ptwoan@fineweb.sft-nc.change.if.hi\endcsname{\ensuremath{-0.9}}
\expandafter\def\csname ptwoan@fineweb.sft-nc.change.if.lo\endcsname{\ensuremath{-7.2}}
\expandafter\def\csname ptwoan@fineweb.sft-nc.change.if.q\endcsname{\ensuremath{q = 0.013}}
\expandafter\def\csname ptwoan@fineweb.sft-nc.change.math\endcsname{\ensuremath{+0.1}}
\expandafter\def\csname ptwoan@fineweb.sft-nc.change.math.ci\endcsname{\ensuremath{[-0.7, +0.9]}}
\expandafter\def\csname ptwoan@fineweb.sft-nc.change.math.hi\endcsname{\ensuremath{+0.9}}
\expandafter\def\csname ptwoan@fineweb.sft-nc.change.math.lo\endcsname{\ensuremath{-0.7}}
\expandafter\def\csname ptwoan@fineweb.sft-nc.change.math.q\endcsname{\ensuremath{q = 0.819}}
\expandafter\def\csname ptwoan@fineweb.sft-nc.change.nonmath\endcsname{\ensuremath{-0.9}}
\expandafter\def\csname ptwoan@fineweb.sft-nc.change.nonmath.ci\endcsname{\ensuremath{[-2.5, +0.6]}}
\expandafter\def\csname ptwoan@fineweb.sft-nc.change.nonmath.hi\endcsname{\ensuremath{+0.6}}
\expandafter\def\csname ptwoan@fineweb.sft-nc.change.nonmath.lo\endcsname{\ensuremath{-2.5}}
\expandafter\def\csname ptwoan@fineweb.sft-nc.change.nonmath.q\endcsname{\ensuremath{q = 0.305}}
\expandafter\def\csname ptwoan@fineweb.sft-nc.change.sci\endcsname{\ensuremath{+0.5}}
\expandafter\def\csname ptwoan@fineweb.sft-nc.change.sci.ci\endcsname{\ensuremath{[-3.4, +4.3]}}
\expandafter\def\csname ptwoan@fineweb.sft-nc.change.sci.hi\endcsname{\ensuremath{+4.3}}
\expandafter\def\csname ptwoan@fineweb.sft-nc.change.sci.lo\endcsname{\ensuremath{-3.4}}
\expandafter\def\csname ptwoan@fineweb.sft-nc.change.sci.q\endcsname{\ensuremath{q = 0.877}}
\expandafter\def\csname ptwoan@fineweb.sft-nc.cutoff.a24\endcsname{0.0}
\expandafter\def\csname ptwoan@fineweb.sft-nc.cutoff.a25\endcsname{0.0}
\expandafter\def\csname ptwoan@fineweb.sft-nc.cutoff.amc\endcsname{0.0}
\expandafter\def\csname ptwoan@fineweb.sft-nc.cutoff.gpqa\endcsname{0.0}
\expandafter\def\csname ptwoan@fineweb.sft-nc.cutoff.gsm8k\endcsname{2.9}
\expandafter\def\csname ptwoan@fineweb.sft-nc.cutoff.he\endcsname{24.0}
\expandafter\def\csname ptwoan@fineweb.sft-nc.cutoff.ife\endcsname{20.1}
\expandafter\def\csname ptwoan@fineweb.sft-nc.cutoff.jee\endcsname{0.0}
\expandafter\def\csname ptwoan@fineweb.sft-nc.cutoff.lcb\endcsname{55.1}
\expandafter\def\csname ptwoan@fineweb.sft-nc.cutoff.m500\endcsname{0.0}
\expandafter\def\csname ptwoan@fineweb.sft-nc.cutoff.mbpp\endcsname{20.7}
\expandafter\def\csname ptwoan@fineweb.sft-nc.noanswer.a24\endcsname{36.7}
\expandafter\def\csname ptwoan@fineweb.sft-nc.noanswer.a25\endcsname{48.9}
\expandafter\def\csname ptwoan@fineweb.sft-nc.noanswer.amc\endcsname{20.8}
\expandafter\def\csname ptwoan@fineweb.sft-nc.noanswer.jee\endcsname{34.2}
\expandafter\def\csname ptwoan@fineweb.sft-nc.noanswer.m500\endcsname{24.1}
\expandafter\def\csname ptwoan@fineweb.sft-nc.nocode.he\endcsname{8.1}
\expandafter\def\csname ptwoan@fineweb.sft-nc.nocode.lcb\endcsname{36.9}
\expandafter\def\csname ptwoan@fineweb.sft-nc.nocode.mbpp\endcsname{4.3}
\expandafter\def\csname ptwoan@fineweb.sft-ot3.change.avg\endcsname{\ensuremath{-1.3}}
\expandafter\def\csname ptwoan@fineweb.sft-ot3.change.avg.ci\endcsname{\ensuremath{[-2.3, -0.5]}}
\expandafter\def\csname ptwoan@fineweb.sft-ot3.change.avg.hi\endcsname{\ensuremath{-0.5}}
\expandafter\def\csname ptwoan@fineweb.sft-ot3.change.avg.lo\endcsname{\ensuremath{-2.3}}
\expandafter\def\csname ptwoan@fineweb.sft-ot3.change.avg.q\endcsname{\ensuremath{q = 0.005}}
\expandafter\def\csname ptwoan@fineweb.sft-ot3.change.code\endcsname{\ensuremath{-1.1}}
\expandafter\def\csname ptwoan@fineweb.sft-ot3.change.code.ci\endcsname{\ensuremath{[-1.9, -0.3]}}
\expandafter\def\csname ptwoan@fineweb.sft-ot3.change.code.hi\endcsname{\ensuremath{-0.3}}
\expandafter\def\csname ptwoan@fineweb.sft-ot3.change.code.lo\endcsname{\ensuremath{-1.9}}
\expandafter\def\csname ptwoan@fineweb.sft-ot3.change.code.q\endcsname{\ensuremath{q = 0.022}}
\expandafter\def\csname ptwoan@fineweb.sft-ot3.change.if\endcsname{\ensuremath{-4.7}}
\expandafter\def\csname ptwoan@fineweb.sft-ot3.change.if.ci\endcsname{\ensuremath{[-8.1, -1.3]}}
\expandafter\def\csname ptwoan@fineweb.sft-ot3.change.if.hi\endcsname{\ensuremath{-1.3}}
\expandafter\def\csname ptwoan@fineweb.sft-ot3.change.if.lo\endcsname{\ensuremath{-8.1}}
\expandafter\def\csname ptwoan@fineweb.sft-ot3.change.if.q\endcsname{\ensuremath{q = 0.006}}
\expandafter\def\csname ptwoan@fineweb.sft-ot3.change.math\endcsname{\ensuremath{-0.1}}
\expandafter\def\csname ptwoan@fineweb.sft-ot3.change.math.ci\endcsname{\ensuremath{[-0.8, +0.5]}}
\expandafter\def\csname ptwoan@fineweb.sft-ot3.change.math.hi\endcsname{\ensuremath{+0.5}}
\expandafter\def\csname ptwoan@fineweb.sft-ot3.change.math.lo\endcsname{\ensuremath{-0.8}}
\expandafter\def\csname ptwoan@fineweb.sft-ot3.change.math.q\endcsname{\ensuremath{q = 0.791}}
\expandafter\def\csname ptwoan@fineweb.sft-ot3.change.nonmath\endcsname{\ensuremath{-2.3}}
\expandafter\def\csname ptwoan@fineweb.sft-ot3.change.nonmath.ci\endcsname{\ensuremath{[-4.0, -0.9]}}
\expandafter\def\csname ptwoan@fineweb.sft-ot3.change.nonmath.hi\endcsname{\ensuremath{-0.9}}
\expandafter\def\csname ptwoan@fineweb.sft-ot3.change.nonmath.lo\endcsname{\ensuremath{-4.0}}
\expandafter\def\csname ptwoan@fineweb.sft-ot3.change.nonmath.q\endcsname{\ensuremath{q = 0.006}}
\expandafter\def\csname ptwoan@fineweb.sft-ot3.change.sci\endcsname{\ensuremath{-3.0}}
\expandafter\def\csname ptwoan@fineweb.sft-ot3.change.sci.ci\endcsname{\ensuremath{[-7.2, +1.2]}}
\expandafter\def\csname ptwoan@fineweb.sft-ot3.change.sci.hi\endcsname{\ensuremath{+1.2}}
\expandafter\def\csname ptwoan@fineweb.sft-ot3.change.sci.lo\endcsname{\ensuremath{-7.2}}
\expandafter\def\csname ptwoan@fineweb.sft-ot3.change.sci.q\endcsname{\ensuremath{q = 0.371}}
\expandafter\def\csname ptwoan@fineweb.sft-ot3.cutoff.a24\endcsname{86.7}
\expandafter\def\csname ptwoan@fineweb.sft-ot3.cutoff.a25\endcsname{91.1}
\expandafter\def\csname ptwoan@fineweb.sft-ot3.cutoff.amc\endcsname{84.2}
\expandafter\def\csname ptwoan@fineweb.sft-ot3.cutoff.gpqa\endcsname{84.7}
\expandafter\def\csname ptwoan@fineweb.sft-ot3.cutoff.gsm8k\endcsname{14.5}
\expandafter\def\csname ptwoan@fineweb.sft-ot3.cutoff.he\endcsname{97.4}
\expandafter\def\csname ptwoan@fineweb.sft-ot3.cutoff.ife\endcsname{79.9}
\expandafter\def\csname ptwoan@fineweb.sft-ot3.cutoff.jee\endcsname{83.1}
\expandafter\def\csname ptwoan@fineweb.sft-ot3.cutoff.lcb\endcsname{99.6}
\expandafter\def\csname ptwoan@fineweb.sft-ot3.cutoff.m500\endcsname{82.0}
\expandafter\def\csname ptwoan@fineweb.sft-ot3.cutoff.mbpp\endcsname{96.7}
\expandafter\def\csname ptwoan@fineweb.sft-ot3.noanswer.a24\endcsname{77.8}
\expandafter\def\csname ptwoan@fineweb.sft-ot3.noanswer.a25\endcsname{90.0}
\expandafter\def\csname ptwoan@fineweb.sft-ot3.noanswer.amc\endcsname{70.8}
\expandafter\def\csname ptwoan@fineweb.sft-ot3.noanswer.jee\endcsname{71.0}
\expandafter\def\csname ptwoan@fineweb.sft-ot3.noanswer.m500\endcsname{71.3}
\expandafter\def\csname ptwoan@fineweb.sft-ot3.nocode.he\endcsname{16.1}
\expandafter\def\csname ptwoan@fineweb.sft-ot3.nocode.lcb\endcsname{60.5}
\expandafter\def\csname ptwoan@fineweb.sft-ot3.nocode.mbpp\endcsname{13.2}
\expandafter\def\csname ptwoan@fineweb.sft-sr.change.code\endcsname{\ensuremath{-1.1}}
\expandafter\def\csname ptwoan@fineweb.sft-sr.change.code.ci\endcsname{\ensuremath{[-1.9, -0.2]}}
\expandafter\def\csname ptwoan@fineweb.sft-sr.change.code.hi\endcsname{\ensuremath{-0.2}}
\expandafter\def\csname ptwoan@fineweb.sft-sr.change.code.lo\endcsname{\ensuremath{-1.9}}
\expandafter\def\csname ptwoan@fineweb.sft-sr.change.code.q\endcsname{\ensuremath{q = 0.024}}
\expandafter\def\csname ptwoan@fineweb.sft-sr.change.if\endcsname{\ensuremath{+0.9}}
\expandafter\def\csname ptwoan@fineweb.sft-sr.change.if.ci\endcsname{\ensuremath{[-2.3, +4.5]}}
\expandafter\def\csname ptwoan@fineweb.sft-sr.change.if.hi\endcsname{\ensuremath{+4.5}}
\expandafter\def\csname ptwoan@fineweb.sft-sr.change.if.lo\endcsname{\ensuremath{-2.3}}
\expandafter\def\csname ptwoan@fineweb.sft-sr.change.if.q\endcsname{\ensuremath{q = 0.628}}
\expandafter\def\csname ptwoan@fineweb.sft-sr.change.math\endcsname{\ensuremath{-0.5}}
\expandafter\def\csname ptwoan@fineweb.sft-sr.change.math.ci\endcsname{\ensuremath{[-1.1, +0.0]}}
\expandafter\def\csname ptwoan@fineweb.sft-sr.change.math.hi\endcsname{\ensuremath{+0.0}}
\expandafter\def\csname ptwoan@fineweb.sft-sr.change.math.lo\endcsname{\ensuremath{-1.1}}
\expandafter\def\csname ptwoan@fineweb.sft-sr.change.math.q\endcsname{\ensuremath{q = 0.060}}
\expandafter\def\csname ptwoan@fineweb.sft-sr.change.nonmath\endcsname{\ensuremath{-1.1}}
\expandafter\def\csname ptwoan@fineweb.sft-sr.change.nonmath.ci\endcsname{\ensuremath{[-2.5, +0.3]}}
\expandafter\def\csname ptwoan@fineweb.sft-sr.change.nonmath.hi\endcsname{\ensuremath{+0.3}}
\expandafter\def\csname ptwoan@fineweb.sft-sr.change.nonmath.lo\endcsname{\ensuremath{-2.5}}
\expandafter\def\csname ptwoan@fineweb.sft-sr.change.nonmath.q\endcsname{\ensuremath{q = 0.181}}
\expandafter\def\csname ptwoan@fineweb.sft-sr.change.sci\endcsname{\ensuremath{-2.1}}
\expandafter\def\csname ptwoan@fineweb.sft-sr.change.sci.ci\endcsname{\ensuremath{[-5.7, +1.7]}}
\expandafter\def\csname ptwoan@fineweb.sft-sr.change.sci.hi\endcsname{\ensuremath{+1.7}}
\expandafter\def\csname ptwoan@fineweb.sft-sr.change.sci.lo\endcsname{\ensuremath{-5.7}}
\expandafter\def\csname ptwoan@fineweb.sft-sr.change.sci.q\endcsname{\ensuremath{q = 0.507}}
\expandafter\def\csname ptwoan@fineweb.sft-sr.cutoff.a24\endcsname{0.0}
\expandafter\def\csname ptwoan@fineweb.sft-sr.cutoff.a25\endcsname{0.0}
\expandafter\def\csname ptwoan@fineweb.sft-sr.cutoff.amc\endcsname{0.0}
\expandafter\def\csname ptwoan@fineweb.sft-sr.cutoff.gpqa\endcsname{0.0}
\expandafter\def\csname ptwoan@fineweb.sft-sr.cutoff.gsm8k\endcsname{12.7}
\expandafter\def\csname ptwoan@fineweb.sft-sr.cutoff.he\endcsname{65.4}
\expandafter\def\csname ptwoan@fineweb.sft-sr.cutoff.ife\endcsname{63.0}
\expandafter\def\csname ptwoan@fineweb.sft-sr.cutoff.jee\endcsname{0.0}
\expandafter\def\csname ptwoan@fineweb.sft-sr.cutoff.lcb\endcsname{91.1}
\expandafter\def\csname ptwoan@fineweb.sft-sr.cutoff.m500\endcsname{0.0}
\expandafter\def\csname ptwoan@fineweb.sft-sr.cutoff.mbpp\endcsname{85.9}
\expandafter\def\csname ptwoan@fineweb.sft-sr.noanswer.a24\endcsname{75.6}
\expandafter\def\csname ptwoan@fineweb.sft-sr.noanswer.a25\endcsname{90.0}
\expandafter\def\csname ptwoan@fineweb.sft-sr.noanswer.amc\endcsname{60.0}
\expandafter\def\csname ptwoan@fineweb.sft-sr.noanswer.jee\endcsname{52.8}
\expandafter\def\csname ptwoan@fineweb.sft-sr.noanswer.m500\endcsname{46.5}
\expandafter\def\csname ptwoan@fineweb.sft-sr.nocode.he\endcsname{7.5}
\expandafter\def\csname ptwoan@fineweb.sft-sr.nocode.lcb\endcsname{58.9}
\expandafter\def\csname ptwoan@fineweb.sft-sr.nocode.mbpp\endcsname{20.9}
\expandafter\def\csname ptwoan@fineweb.sft.cutoff.a24\endcsname{3.3}
\expandafter\def\csname ptwoan@fineweb.sft.cutoff.a25\endcsname{12.2}
\expandafter\def\csname ptwoan@fineweb.sft.cutoff.amc\endcsname{0.0}
\expandafter\def\csname ptwoan@fineweb.sft.cutoff.gpqa\endcsname{0.2}
\expandafter\def\csname ptwoan@fineweb.sft.cutoff.gsm8k\endcsname{1.4}
\expandafter\def\csname ptwoan@fineweb.sft.cutoff.he\endcsname{2.4}
\expandafter\def\csname ptwoan@fineweb.sft.cutoff.ife\endcsname{1.9}
\expandafter\def\csname ptwoan@fineweb.sft.cutoff.jee\endcsname{3.2}
\expandafter\def\csname ptwoan@fineweb.sft.cutoff.lcb\endcsname{5.3}
\expandafter\def\csname ptwoan@fineweb.sft.cutoff.m500\endcsname{2.2}
\expandafter\def\csname ptwoan@fineweb.sft.cutoff.mbpp\endcsname{1.8}
\expandafter\def\csname ptwoan@fineweb.sft.noanswer.a24\endcsname{58.9}
\expandafter\def\csname ptwoan@fineweb.sft.noanswer.a25\endcsname{63.3}
\expandafter\def\csname ptwoan@fineweb.sft.noanswer.amc\endcsname{55.0}
\expandafter\def\csname ptwoan@fineweb.sft.noanswer.jee\endcsname{43.9}
\expandafter\def\csname ptwoan@fineweb.sft.noanswer.m500\endcsname{58.2}
\expandafter\def\csname ptwoan@fineweb.sft.nocode.he\endcsname{0.4}
\expandafter\def\csname ptwoan@fineweb.sft.nocode.lcb\endcsname{0.7}
\expandafter\def\csname ptwoan@fineweb.sft.nocode.mbpp\endcsname{0.9}
\expandafter\def\csname ptwoan@mv.ar.change.code\endcsname{\ensuremath{+8.5}}
\expandafter\def\csname ptwoan@mv.ar.change.code.ci\endcsname{\ensuremath{[+2.4, +14.7]}}
\expandafter\def\csname ptwoan@mv.ar.change.code.hi\endcsname{\ensuremath{+14.7}}
\expandafter\def\csname ptwoan@mv.ar.change.code.lo\endcsname{\ensuremath{+2.4}}
\expandafter\def\csname ptwoan@mv.ar.change.code.q\endcsname{\ensuremath{q = 0.023}}
\expandafter\def\csname ptwoan@mv.ar.change.if\endcsname{\ensuremath{-6.4}}
\expandafter\def\csname ptwoan@mv.ar.change.if.ci\endcsname{\ensuremath{[-9.3, -3.6]}}
\expandafter\def\csname ptwoan@mv.ar.change.if.hi\endcsname{\ensuremath{-3.6}}
\expandafter\def\csname ptwoan@mv.ar.change.if.lo\endcsname{\ensuremath{-9.3}}
\expandafter\def\csname ptwoan@mv.ar.change.if.q\endcsname{\ensuremath{q < 0.001}}
\expandafter\def\csname ptwoan@mv.ar.change.math\endcsname{\ensuremath{+10.6}}
\expandafter\def\csname ptwoan@mv.ar.change.math.ci\endcsname{\ensuremath{[+8.2, +13.1]}}
\expandafter\def\csname ptwoan@mv.ar.change.math.hi\endcsname{\ensuremath{+13.1}}
\expandafter\def\csname ptwoan@mv.ar.change.math.lo\endcsname{\ensuremath{+8.2}}
\expandafter\def\csname ptwoan@mv.ar.change.math.q\endcsname{\ensuremath{q = 0.001}}
\expandafter\def\csname ptwoan@mv.ar.change.nonmath\endcsname{\ensuremath{+5.3}}
\expandafter\def\csname ptwoan@mv.ar.change.nonmath.ci\endcsname{\ensuremath{[+1.9, +8.7]}}
\expandafter\def\csname ptwoan@mv.ar.change.nonmath.hi\endcsname{\ensuremath{+8.7}}
\expandafter\def\csname ptwoan@mv.ar.change.nonmath.lo\endcsname{\ensuremath{+1.9}}
\expandafter\def\csname ptwoan@mv.ar.change.nonmath.q\endcsname{\ensuremath{q = 0.006}}
\expandafter\def\csname ptwoan@mv.ar.change.sci\endcsname{\ensuremath{+6.4}}
\expandafter\def\csname ptwoan@mv.ar.change.sci.ci\endcsname{\ensuremath{[+2.6, +10.2]}}
\expandafter\def\csname ptwoan@mv.ar.change.sci.hi\endcsname{\ensuremath{+10.2}}
\expandafter\def\csname ptwoan@mv.ar.change.sci.lo\endcsname{\ensuremath{+2.6}}
\expandafter\def\csname ptwoan@mv.ar.change.sci.q\endcsname{\ensuremath{q = 0.013}}
\expandafter\def\csname ptwoan@mv.ar.cutoff.a24\endcsname{0.0}
\expandafter\def\csname ptwoan@mv.ar.cutoff.a25\endcsname{0.0}
\expandafter\def\csname ptwoan@mv.ar.cutoff.amc\endcsname{0.0}
\expandafter\def\csname ptwoan@mv.ar.cutoff.gpqa\endcsname{0.0}
\expandafter\def\csname ptwoan@mv.ar.cutoff.gsm8k\endcsname{0.3}
\expandafter\def\csname ptwoan@mv.ar.cutoff.he\endcsname{18.1}
\expandafter\def\csname ptwoan@mv.ar.cutoff.ife\endcsname{4.2}
\expandafter\def\csname ptwoan@mv.ar.cutoff.jee\endcsname{0.0}
\expandafter\def\csname ptwoan@mv.ar.cutoff.lcb\endcsname{65.6}
\expandafter\def\csname ptwoan@mv.ar.cutoff.m500\endcsname{0.0}
\expandafter\def\csname ptwoan@mv.ar.cutoff.mbpp\endcsname{34.1}
\expandafter\def\csname ptwoan@mv.ar.noanswer.a24\endcsname{40.0}
\expandafter\def\csname ptwoan@mv.ar.noanswer.a25\endcsname{43.3}
\expandafter\def\csname ptwoan@mv.ar.noanswer.amc\endcsname{21.7}
\expandafter\def\csname ptwoan@mv.ar.noanswer.jee\endcsname{14.5}
\expandafter\def\csname ptwoan@mv.ar.noanswer.m500\endcsname{7.4}
\expandafter\def\csname ptwoan@mv.ar.nocode.he\endcsname{3.3}
\expandafter\def\csname ptwoan@mv.ar.nocode.lcb\endcsname{26.7}
\expandafter\def\csname ptwoan@mv.ar.nocode.mbpp\endcsname{8.3}
\expandafter\def\csname ptwoan@mv.base.cutoff.a24\endcsname{21.1}
\expandafter\def\csname ptwoan@mv.base.cutoff.a25\endcsname{13.3}
\expandafter\def\csname ptwoan@mv.base.cutoff.amc\endcsname{14.2}
\expandafter\def\csname ptwoan@mv.base.cutoff.gpqa\endcsname{0.0}
\expandafter\def\csname ptwoan@mv.base.cutoff.gsm8k\endcsname{0.0}
\expandafter\def\csname ptwoan@mv.base.cutoff.he\endcsname{0.0}
\expandafter\def\csname ptwoan@mv.base.cutoff.ife\endcsname{1.1}
\expandafter\def\csname ptwoan@mv.base.cutoff.jee\endcsname{0.1}
\expandafter\def\csname ptwoan@mv.base.cutoff.lcb\endcsname{9.8}
\expandafter\def\csname ptwoan@mv.base.cutoff.m500\endcsname{6.1}
\expandafter\def\csname ptwoan@mv.base.cutoff.mbpp\endcsname{0.3}
\expandafter\def\csname ptwoan@mv.base.noanswer.a24\endcsname{18.9}
\expandafter\def\csname ptwoan@mv.base.noanswer.a25\endcsname{16.7}
\expandafter\def\csname ptwoan@mv.base.noanswer.amc\endcsname{15.0}
\expandafter\def\csname ptwoan@mv.base.noanswer.jee\endcsname{3.9}
\expandafter\def\csname ptwoan@mv.base.noanswer.m500\endcsname{6.9}
\expandafter\def\csname ptwoan@mv.base.nocode.he\endcsname{0.0}
\expandafter\def\csname ptwoan@mv.base.nocode.lcb\endcsname{5.8}
\expandafter\def\csname ptwoan@mv.base.nocode.mbpp\endcsname{0.0}
\expandafter\def\csname ptwoan@mv.dpo-ar.change.code\endcsname{\ensuremath{+5.3}}
\expandafter\def\csname ptwoan@mv.dpo-ar.change.code.ci\endcsname{\ensuremath{[-0.9, +11.3]}}
\expandafter\def\csname ptwoan@mv.dpo-ar.change.code.hi\endcsname{\ensuremath{+11.3}}
\expandafter\def\csname ptwoan@mv.dpo-ar.change.code.lo\endcsname{\ensuremath{-0.9}}
\expandafter\def\csname ptwoan@mv.dpo-ar.change.code.q\endcsname{\ensuremath{q = 0.150}}
\expandafter\def\csname ptwoan@mv.dpo-ar.change.if\endcsname{\ensuremath{-12.5}}
\expandafter\def\csname ptwoan@mv.dpo-ar.change.if.ci\endcsname{\ensuremath{[-16.1, -9.0]}}
\expandafter\def\csname ptwoan@mv.dpo-ar.change.if.hi\endcsname{\ensuremath{-9.0}}
\expandafter\def\csname ptwoan@mv.dpo-ar.change.if.lo\endcsname{\ensuremath{-16.1}}
\expandafter\def\csname ptwoan@mv.dpo-ar.change.if.q\endcsname{\ensuremath{q < 0.001}}
\expandafter\def\csname ptwoan@mv.dpo-ar.change.math\endcsname{\ensuremath{+20.0}}
\expandafter\def\csname ptwoan@mv.dpo-ar.change.math.ci\endcsname{\ensuremath{[+16.1, +24.3]}}
\expandafter\def\csname ptwoan@mv.dpo-ar.change.math.hi\endcsname{\ensuremath{+24.3}}
\expandafter\def\csname ptwoan@mv.dpo-ar.change.math.lo\endcsname{\ensuremath{+16.1}}
\expandafter\def\csname ptwoan@mv.dpo-ar.change.math.q\endcsname{\ensuremath{q = 0.001}}
\expandafter\def\csname ptwoan@mv.dpo-ar.change.nonmath\endcsname{\ensuremath{+2.9}}
\expandafter\def\csname ptwoan@mv.dpo-ar.change.nonmath.ci\endcsname{\ensuremath{[-0.5, +6.3]}}
\expandafter\def\csname ptwoan@mv.dpo-ar.change.nonmath.hi\endcsname{\ensuremath{+6.3}}
\expandafter\def\csname ptwoan@mv.dpo-ar.change.nonmath.lo\endcsname{\ensuremath{-0.5}}
\expandafter\def\csname ptwoan@mv.dpo-ar.change.nonmath.q\endcsname{\ensuremath{q = 0.137}}
\expandafter\def\csname ptwoan@mv.dpo-ar.change.sci\endcsname{\ensuremath{+7.1}}
\expandafter\def\csname ptwoan@mv.dpo-ar.change.sci.ci\endcsname{\ensuremath{[+3.2, +11.0]}}
\expandafter\def\csname ptwoan@mv.dpo-ar.change.sci.hi\endcsname{\ensuremath{+11.0}}
\expandafter\def\csname ptwoan@mv.dpo-ar.change.sci.lo\endcsname{\ensuremath{+3.2}}
\expandafter\def\csname ptwoan@mv.dpo-ar.change.sci.q\endcsname{\ensuremath{q = 0.010}}
\expandafter\def\csname ptwoan@mv.dpo-ar.cutoff.a24\endcsname{0.0}
\expandafter\def\csname ptwoan@mv.dpo-ar.cutoff.a25\endcsname{0.0}
\expandafter\def\csname ptwoan@mv.dpo-ar.cutoff.amc\endcsname{0.0}
\expandafter\def\csname ptwoan@mv.dpo-ar.cutoff.gpqa\endcsname{0.0}
\expandafter\def\csname ptwoan@mv.dpo-ar.cutoff.gsm8k\endcsname{1.4}
\expandafter\def\csname ptwoan@mv.dpo-ar.cutoff.he\endcsname{24.2}
\expandafter\def\csname ptwoan@mv.dpo-ar.cutoff.ife\endcsname{10.7}
\expandafter\def\csname ptwoan@mv.dpo-ar.cutoff.jee\endcsname{0.0}
\expandafter\def\csname ptwoan@mv.dpo-ar.cutoff.lcb\endcsname{67.1}
\expandafter\def\csname ptwoan@mv.dpo-ar.cutoff.m500\endcsname{0.0}
\expandafter\def\csname ptwoan@mv.dpo-ar.cutoff.mbpp\endcsname{39.1}
\expandafter\def\csname ptwoan@mv.dpo-ar.noanswer.a24\endcsname{33.3}
\expandafter\def\csname ptwoan@mv.dpo-ar.noanswer.a25\endcsname{30.0}
\expandafter\def\csname ptwoan@mv.dpo-ar.noanswer.amc\endcsname{26.7}
\expandafter\def\csname ptwoan@mv.dpo-ar.noanswer.jee\endcsname{15.0}
\expandafter\def\csname ptwoan@mv.dpo-ar.noanswer.m500\endcsname{7.6}
\expandafter\def\csname ptwoan@mv.dpo-ar.nocode.he\endcsname{7.9}
\expandafter\def\csname ptwoan@mv.dpo-ar.nocode.lcb\endcsname{27.5}
\expandafter\def\csname ptwoan@mv.dpo-ar.nocode.mbpp\endcsname{11.4}
\expandafter\def\csname ptwoan@mv.dpo-nc.change.code\endcsname{\ensuremath{+5.5}}
\expandafter\def\csname ptwoan@mv.dpo-nc.change.code.ci\endcsname{\ensuremath{[-0.5, +11.8]}}
\expandafter\def\csname ptwoan@mv.dpo-nc.change.code.hi\endcsname{\ensuremath{+11.8}}
\expandafter\def\csname ptwoan@mv.dpo-nc.change.code.lo\endcsname{\ensuremath{-0.5}}
\expandafter\def\csname ptwoan@mv.dpo-nc.change.code.q\endcsname{\ensuremath{q = 0.131}}
\expandafter\def\csname ptwoan@mv.dpo-nc.change.if\endcsname{\ensuremath{-10.7}}
\expandafter\def\csname ptwoan@mv.dpo-nc.change.if.ci\endcsname{\ensuremath{[-14.1, -7.5]}}
\expandafter\def\csname ptwoan@mv.dpo-nc.change.if.hi\endcsname{\ensuremath{-7.5}}
\expandafter\def\csname ptwoan@mv.dpo-nc.change.if.lo\endcsname{\ensuremath{-14.1}}
\expandafter\def\csname ptwoan@mv.dpo-nc.change.if.q\endcsname{\ensuremath{q < 0.001}}
\expandafter\def\csname ptwoan@mv.dpo-nc.change.math\endcsname{\ensuremath{+23.3}}
\expandafter\def\csname ptwoan@mv.dpo-nc.change.math.ci\endcsname{\ensuremath{[+19.6, +27.3]}}
\expandafter\def\csname ptwoan@mv.dpo-nc.change.math.hi\endcsname{\ensuremath{+27.3}}
\expandafter\def\csname ptwoan@mv.dpo-nc.change.math.lo\endcsname{\ensuremath{+19.6}}
\expandafter\def\csname ptwoan@mv.dpo-nc.change.math.q\endcsname{\ensuremath{q = 0.001}}
\expandafter\def\csname ptwoan@mv.dpo-nc.change.nonmath\endcsname{\ensuremath{+3.5}}
\expandafter\def\csname ptwoan@mv.dpo-nc.change.nonmath.ci\endcsname{\ensuremath{[+0.1, +6.8]}}
\expandafter\def\csname ptwoan@mv.dpo-nc.change.nonmath.hi\endcsname{\ensuremath{+6.8}}
\expandafter\def\csname ptwoan@mv.dpo-nc.change.nonmath.lo\endcsname{\ensuremath{+0.1}}
\expandafter\def\csname ptwoan@mv.dpo-nc.change.nonmath.q\endcsname{\ensuremath{q = 0.082}}
\expandafter\def\csname ptwoan@mv.dpo-nc.change.sci\endcsname{\ensuremath{+7.7}}
\expandafter\def\csname ptwoan@mv.dpo-nc.change.sci.ci\endcsname{\ensuremath{[+3.7, +11.4]}}
\expandafter\def\csname ptwoan@mv.dpo-nc.change.sci.hi\endcsname{\ensuremath{+11.4}}
\expandafter\def\csname ptwoan@mv.dpo-nc.change.sci.lo\endcsname{\ensuremath{+3.7}}
\expandafter\def\csname ptwoan@mv.dpo-nc.change.sci.q\endcsname{\ensuremath{q = 0.005}}
\expandafter\def\csname ptwoan@mv.dpo-nc.cutoff.a24\endcsname{0.0}
\expandafter\def\csname ptwoan@mv.dpo-nc.cutoff.a25\endcsname{0.0}
\expandafter\def\csname ptwoan@mv.dpo-nc.cutoff.amc\endcsname{0.0}
\expandafter\def\csname ptwoan@mv.dpo-nc.cutoff.gpqa\endcsname{0.0}
\expandafter\def\csname ptwoan@mv.dpo-nc.cutoff.gsm8k\endcsname{3.8}
\expandafter\def\csname ptwoan@mv.dpo-nc.cutoff.he\endcsname{21.7}
\expandafter\def\csname ptwoan@mv.dpo-nc.cutoff.ife\endcsname{7.4}
\expandafter\def\csname ptwoan@mv.dpo-nc.cutoff.jee\endcsname{0.0}
\expandafter\def\csname ptwoan@mv.dpo-nc.cutoff.lcb\endcsname{65.5}
\expandafter\def\csname ptwoan@mv.dpo-nc.cutoff.m500\endcsname{0.0}
\expandafter\def\csname ptwoan@mv.dpo-nc.cutoff.mbpp\endcsname{33.9}
\expandafter\def\csname ptwoan@mv.dpo-nc.noanswer.a24\endcsname{36.7}
\expandafter\def\csname ptwoan@mv.dpo-nc.noanswer.a25\endcsname{47.8}
\expandafter\def\csname ptwoan@mv.dpo-nc.noanswer.amc\endcsname{22.5}
\expandafter\def\csname ptwoan@mv.dpo-nc.noanswer.jee\endcsname{16.4}
\expandafter\def\csname ptwoan@mv.dpo-nc.noanswer.m500\endcsname{7.3}
\expandafter\def\csname ptwoan@mv.dpo-nc.nocode.he\endcsname{5.9}
\expandafter\def\csname ptwoan@mv.dpo-nc.nocode.lcb\endcsname{27.8}
\expandafter\def\csname ptwoan@mv.dpo-nc.nocode.mbpp\endcsname{11.3}
\expandafter\def\csname ptwoan@mv.dpo-ot3.change.avg\endcsname{\ensuremath{+0.5}}
\expandafter\def\csname ptwoan@mv.dpo-ot3.change.avg.ci\endcsname{\ensuremath{[-1.5, +2.7]}}
\expandafter\def\csname ptwoan@mv.dpo-ot3.change.avg.hi\endcsname{\ensuremath{+2.7}}
\expandafter\def\csname ptwoan@mv.dpo-ot3.change.avg.lo\endcsname{\ensuremath{-1.5}}
\expandafter\def\csname ptwoan@mv.dpo-ot3.change.avg.q\endcsname{\ensuremath{q = 0.644}}
\expandafter\def\csname ptwoan@mv.dpo-ot3.change.code\endcsname{\ensuremath{+0.3}}
\expandafter\def\csname ptwoan@mv.dpo-ot3.change.code.ci\endcsname{\ensuremath{[-5.7, +6.4]}}
\expandafter\def\csname ptwoan@mv.dpo-ot3.change.code.hi\endcsname{\ensuremath{+6.4}}
\expandafter\def\csname ptwoan@mv.dpo-ot3.change.code.lo\endcsname{\ensuremath{-5.7}}
\expandafter\def\csname ptwoan@mv.dpo-ot3.change.code.q\endcsname{\ensuremath{q = 0.935}}
\expandafter\def\csname ptwoan@mv.dpo-ot3.change.if\endcsname{\ensuremath{-5.3}}
\expandafter\def\csname ptwoan@mv.dpo-ot3.change.if.ci\endcsname{\ensuremath{[-7.9, -2.9]}}
\expandafter\def\csname ptwoan@mv.dpo-ot3.change.if.hi\endcsname{\ensuremath{-2.9}}
\expandafter\def\csname ptwoan@mv.dpo-ot3.change.if.lo\endcsname{\ensuremath{-7.9}}
\expandafter\def\csname ptwoan@mv.dpo-ot3.change.if.q\endcsname{\ensuremath{q < 0.001}}
\expandafter\def\csname ptwoan@mv.dpo-ot3.change.math\endcsname{\ensuremath{+1.4}}
\expandafter\def\csname ptwoan@mv.dpo-ot3.change.math.ci\endcsname{\ensuremath{[-0.8, +3.8]}}
\expandafter\def\csname ptwoan@mv.dpo-ot3.change.math.hi\endcsname{\ensuremath{+3.8}}
\expandafter\def\csname ptwoan@mv.dpo-ot3.change.math.lo\endcsname{\ensuremath{-0.8}}
\expandafter\def\csname ptwoan@mv.dpo-ot3.change.math.q\endcsname{\ensuremath{q = 0.327}}
\expandafter\def\csname ptwoan@mv.dpo-ot3.change.nonmath\endcsname{\ensuremath{-0.2}}
\expandafter\def\csname ptwoan@mv.dpo-ot3.change.nonmath.ci\endcsname{\ensuremath{[-3.3, +3.0]}}
\expandafter\def\csname ptwoan@mv.dpo-ot3.change.nonmath.hi\endcsname{\ensuremath{+3.0}}
\expandafter\def\csname ptwoan@mv.dpo-ot3.change.nonmath.lo\endcsname{\ensuremath{-3.3}}
\expandafter\def\csname ptwoan@mv.dpo-ot3.change.nonmath.q\endcsname{\ensuremath{q = 0.906}}
\expandafter\def\csname ptwoan@mv.dpo-ot3.change.sci\endcsname{\ensuremath{+1.6}}
\expandafter\def\csname ptwoan@mv.dpo-ot3.change.sci.ci\endcsname{\ensuremath{[-0.5, +3.6]}}
\expandafter\def\csname ptwoan@mv.dpo-ot3.change.sci.hi\endcsname{\ensuremath{+3.6}}
\expandafter\def\csname ptwoan@mv.dpo-ot3.change.sci.lo\endcsname{\ensuremath{-0.5}}
\expandafter\def\csname ptwoan@mv.dpo-ot3.change.sci.q\endcsname{\ensuremath{q = 0.308}}
\expandafter\def\csname ptwoan@mv.dpo-ot3.cutoff.a24\endcsname{24.4}
\expandafter\def\csname ptwoan@mv.dpo-ot3.cutoff.a25\endcsname{31.1}
\expandafter\def\csname ptwoan@mv.dpo-ot3.cutoff.amc\endcsname{9.2}
\expandafter\def\csname ptwoan@mv.dpo-ot3.cutoff.gpqa\endcsname{15.7}
\expandafter\def\csname ptwoan@mv.dpo-ot3.cutoff.gsm8k\endcsname{1.3}
\expandafter\def\csname ptwoan@mv.dpo-ot3.cutoff.he\endcsname{6.9}
\expandafter\def\csname ptwoan@mv.dpo-ot3.cutoff.ife\endcsname{24.0}
\expandafter\def\csname ptwoan@mv.dpo-ot3.cutoff.jee\endcsname{12.2}
\expandafter\def\csname ptwoan@mv.dpo-ot3.cutoff.lcb\endcsname{4.4}
\expandafter\def\csname ptwoan@mv.dpo-ot3.cutoff.m500\endcsname{12.5}
\expandafter\def\csname ptwoan@mv.dpo-ot3.cutoff.mbpp\endcsname{1.7}
\expandafter\def\csname ptwoan@mv.dpo-ot3.noanswer.a24\endcsname{16.7}
\expandafter\def\csname ptwoan@mv.dpo-ot3.noanswer.a25\endcsname{15.6}
\expandafter\def\csname ptwoan@mv.dpo-ot3.noanswer.amc\endcsname{4.2}
\expandafter\def\csname ptwoan@mv.dpo-ot3.noanswer.jee\endcsname{4.7}
\expandafter\def\csname ptwoan@mv.dpo-ot3.noanswer.m500\endcsname{5.8}
\expandafter\def\csname ptwoan@mv.dpo-ot3.nocode.he\endcsname{0.0}
\expandafter\def\csname ptwoan@mv.dpo-ot3.nocode.lcb\endcsname{0.9}
\expandafter\def\csname ptwoan@mv.dpo-ot3.nocode.mbpp\endcsname{0.1}
\expandafter\def\csname ptwoan@mv.dpo-sr.change.code\endcsname{\ensuremath{-9.9}}
\expandafter\def\csname ptwoan@mv.dpo-sr.change.code.ci\endcsname{\ensuremath{[-15.5, -4.2]}}
\expandafter\def\csname ptwoan@mv.dpo-sr.change.code.hi\endcsname{\ensuremath{-4.2}}
\expandafter\def\csname ptwoan@mv.dpo-sr.change.code.lo\endcsname{\ensuremath{-15.5}}
\expandafter\def\csname ptwoan@mv.dpo-sr.change.code.q\endcsname{\ensuremath{q = 0.013}}
\expandafter\def\csname ptwoan@mv.dpo-sr.change.if\endcsname{\ensuremath{-13.4}}
\expandafter\def\csname ptwoan@mv.dpo-sr.change.if.ci\endcsname{\ensuremath{[-17.4, -9.6]}}
\expandafter\def\csname ptwoan@mv.dpo-sr.change.if.hi\endcsname{\ensuremath{-9.6}}
\expandafter\def\csname ptwoan@mv.dpo-sr.change.if.lo\endcsname{\ensuremath{-17.4}}
\expandafter\def\csname ptwoan@mv.dpo-sr.change.if.q\endcsname{\ensuremath{q < 0.001}}
\expandafter\def\csname ptwoan@mv.dpo-sr.change.math\endcsname{\ensuremath{+11.9}}
\expandafter\def\csname ptwoan@mv.dpo-sr.change.math.ci\endcsname{\ensuremath{[+9.4, +14.8]}}
\expandafter\def\csname ptwoan@mv.dpo-sr.change.math.hi\endcsname{\ensuremath{+14.8}}
\expandafter\def\csname ptwoan@mv.dpo-sr.change.math.lo\endcsname{\ensuremath{+9.4}}
\expandafter\def\csname ptwoan@mv.dpo-sr.change.math.q\endcsname{\ensuremath{q = 0.001}}
\expandafter\def\csname ptwoan@mv.dpo-sr.change.nonmath\endcsname{\ensuremath{-7.3}}
\expandafter\def\csname ptwoan@mv.dpo-sr.change.nonmath.ci\endcsname{\ensuremath{[-10.6, -3.9]}}
\expandafter\def\csname ptwoan@mv.dpo-sr.change.nonmath.hi\endcsname{\ensuremath{-3.9}}
\expandafter\def\csname ptwoan@mv.dpo-sr.change.nonmath.lo\endcsname{\ensuremath{-10.6}}
\expandafter\def\csname ptwoan@mv.dpo-sr.change.nonmath.q\endcsname{\ensuremath{q = 0.002}}
\expandafter\def\csname ptwoan@mv.dpo-sr.change.sci\endcsname{\ensuremath{-0.4}}
\expandafter\def\csname ptwoan@mv.dpo-sr.change.sci.ci\endcsname{\ensuremath{[-4.4, +3.6]}}
\expandafter\def\csname ptwoan@mv.dpo-sr.change.sci.hi\endcsname{\ensuremath{+3.6}}
\expandafter\def\csname ptwoan@mv.dpo-sr.change.sci.lo\endcsname{\ensuremath{-4.4}}
\expandafter\def\csname ptwoan@mv.dpo-sr.change.sci.q\endcsname{\ensuremath{q = 0.883}}
\expandafter\def\csname ptwoan@mv.dpo-sr.cutoff.a24\endcsname{0.0}
\expandafter\def\csname ptwoan@mv.dpo-sr.cutoff.a25\endcsname{0.0}
\expandafter\def\csname ptwoan@mv.dpo-sr.cutoff.amc\endcsname{0.0}
\expandafter\def\csname ptwoan@mv.dpo-sr.cutoff.gpqa\endcsname{0.0}
\expandafter\def\csname ptwoan@mv.dpo-sr.cutoff.gsm8k\endcsname{5.8}
\expandafter\def\csname ptwoan@mv.dpo-sr.cutoff.he\endcsname{22.8}
\expandafter\def\csname ptwoan@mv.dpo-sr.cutoff.ife\endcsname{54.5}
\expandafter\def\csname ptwoan@mv.dpo-sr.cutoff.jee\endcsname{0.0}
\expandafter\def\csname ptwoan@mv.dpo-sr.cutoff.lcb\endcsname{72.9}
\expandafter\def\csname ptwoan@mv.dpo-sr.cutoff.m500\endcsname{0.0}
\expandafter\def\csname ptwoan@mv.dpo-sr.cutoff.mbpp\endcsname{34.3}
\expandafter\def\csname ptwoan@mv.dpo-sr.noanswer.a24\endcsname{77.8}
\expandafter\def\csname ptwoan@mv.dpo-sr.noanswer.a25\endcsname{72.2}
\expandafter\def\csname ptwoan@mv.dpo-sr.noanswer.amc\endcsname{42.5}
\expandafter\def\csname ptwoan@mv.dpo-sr.noanswer.jee\endcsname{46.1}
\expandafter\def\csname ptwoan@mv.dpo-sr.noanswer.m500\endcsname{20.7}
\expandafter\def\csname ptwoan@mv.dpo-sr.nocode.he\endcsname{8.5}
\expandafter\def\csname ptwoan@mv.dpo-sr.nocode.lcb\endcsname{42.0}
\expandafter\def\csname ptwoan@mv.dpo-sr.nocode.mbpp\endcsname{14.5}
\expandafter\def\csname ptwoan@mv.dpo.change.avg\endcsname{\ensuremath{+1.3}}
\expandafter\def\csname ptwoan@mv.dpo.change.avg.ci\endcsname{\ensuremath{[-0.5, +3.2]}}
\expandafter\def\csname ptwoan@mv.dpo.change.avg.hi\endcsname{\ensuremath{+3.2}}
\expandafter\def\csname ptwoan@mv.dpo.change.avg.lo\endcsname{\ensuremath{-0.5}}
\expandafter\def\csname ptwoan@mv.dpo.change.avg.q\endcsname{\ensuremath{q = 0.194}}
\expandafter\def\csname ptwoan@mv.dpo.change.code\endcsname{\ensuremath{+1.6}}
\expandafter\def\csname ptwoan@mv.dpo.change.code.ci\endcsname{\ensuremath{[-4.4, +7.4]}}
\expandafter\def\csname ptwoan@mv.dpo.change.code.hi\endcsname{\ensuremath{+7.4}}
\expandafter\def\csname ptwoan@mv.dpo.change.code.lo\endcsname{\ensuremath{-4.4}}
\expandafter\def\csname ptwoan@mv.dpo.change.code.q\endcsname{\ensuremath{q = 0.653}}
\expandafter\def\csname ptwoan@mv.dpo.change.if\endcsname{\ensuremath{+0.6}}
\expandafter\def\csname ptwoan@mv.dpo.change.if.ci\endcsname{\ensuremath{[-1.9, +3.2]}}
\expandafter\def\csname ptwoan@mv.dpo.change.if.hi\endcsname{\ensuremath{+3.2}}
\expandafter\def\csname ptwoan@mv.dpo.change.if.lo\endcsname{\ensuremath{-1.9}}
\expandafter\def\csname ptwoan@mv.dpo.change.if.q\endcsname{\ensuremath{q = 0.679}}
\expandafter\def\csname ptwoan@mv.dpo.change.math\endcsname{\ensuremath{+1.8}}
\expandafter\def\csname ptwoan@mv.dpo.change.math.ci\endcsname{\ensuremath{[+0.2, +3.4]}}
\expandafter\def\csname ptwoan@mv.dpo.change.math.hi\endcsname{\ensuremath{+3.4}}
\expandafter\def\csname ptwoan@mv.dpo.change.math.lo\endcsname{\ensuremath{+0.2}}
\expandafter\def\csname ptwoan@mv.dpo.change.math.q\endcsname{\ensuremath{q = 0.047}}
\expandafter\def\csname ptwoan@mv.dpo.change.nonmath\endcsname{\ensuremath{+0.9}}
\expandafter\def\csname ptwoan@mv.dpo.change.nonmath.ci\endcsname{\ensuremath{[-2.2, +3.9]}}
\expandafter\def\csname ptwoan@mv.dpo.change.nonmath.hi\endcsname{\ensuremath{+3.9}}
\expandafter\def\csname ptwoan@mv.dpo.change.nonmath.lo\endcsname{\ensuremath{-2.2}}
\expandafter\def\csname ptwoan@mv.dpo.change.nonmath.q\endcsname{\ensuremath{q = 0.614}}
\expandafter\def\csname ptwoan@mv.dpo.change.sci\endcsname{\ensuremath{+0.1}}
\expandafter\def\csname ptwoan@mv.dpo.change.sci.ci\endcsname{\ensuremath{[-0.7, +0.9]}}
\expandafter\def\csname ptwoan@mv.dpo.change.sci.hi\endcsname{\ensuremath{+0.9}}
\expandafter\def\csname ptwoan@mv.dpo.change.sci.lo\endcsname{\ensuremath{-0.7}}
\expandafter\def\csname ptwoan@mv.dpo.change.sci.q\endcsname{\ensuremath{q = 0.877}}
\expandafter\def\csname ptwoan@mv.dpo.cutoff.a24\endcsname{0.0}
\expandafter\def\csname ptwoan@mv.dpo.cutoff.a25\endcsname{7.8}
\expandafter\def\csname ptwoan@mv.dpo.cutoff.amc\endcsname{0.0}
\expandafter\def\csname ptwoan@mv.dpo.cutoff.gpqa\endcsname{0.0}
\expandafter\def\csname ptwoan@mv.dpo.cutoff.gsm8k\endcsname{0.5}
\expandafter\def\csname ptwoan@mv.dpo.cutoff.he\endcsname{0.2}
\expandafter\def\csname ptwoan@mv.dpo.cutoff.ife\endcsname{3.1}
\expandafter\def\csname ptwoan@mv.dpo.cutoff.jee\endcsname{0.5}
\expandafter\def\csname ptwoan@mv.dpo.cutoff.lcb\endcsname{0.4}
\expandafter\def\csname ptwoan@mv.dpo.cutoff.m500\endcsname{0.3}
\expandafter\def\csname ptwoan@mv.dpo.cutoff.mbpp\endcsname{0.1}
\expandafter\def\csname ptwoan@mv.dpo.noanswer.a24\endcsname{23.3}
\expandafter\def\csname ptwoan@mv.dpo.noanswer.a25\endcsname{21.1}
\expandafter\def\csname ptwoan@mv.dpo.noanswer.amc\endcsname{11.7}
\expandafter\def\csname ptwoan@mv.dpo.noanswer.jee\endcsname{20.6}
\expandafter\def\csname ptwoan@mv.dpo.noanswer.m500\endcsname{13.8}
\expandafter\def\csname ptwoan@mv.dpo.nocode.he\endcsname{0.0}
\expandafter\def\csname ptwoan@mv.dpo.nocode.lcb\endcsname{0.0}
\expandafter\def\csname ptwoan@mv.dpo.nocode.mbpp\endcsname{0.0}
\expandafter\def\csname ptwoan@mv.nc.change.code\endcsname{\ensuremath{+7.0}}
\expandafter\def\csname ptwoan@mv.nc.change.code.ci\endcsname{\ensuremath{[+1.2, +13.2]}}
\expandafter\def\csname ptwoan@mv.nc.change.code.hi\endcsname{\ensuremath{+13.2}}
\expandafter\def\csname ptwoan@mv.nc.change.code.lo\endcsname{\ensuremath{+1.2}}
\expandafter\def\csname ptwoan@mv.nc.change.code.q\endcsname{\ensuremath{q = 0.038}}
\expandafter\def\csname ptwoan@mv.nc.change.if\endcsname{\ensuremath{-3.5}}
\expandafter\def\csname ptwoan@mv.nc.change.if.ci\endcsname{\ensuremath{[-6.2, -0.7]}}
\expandafter\def\csname ptwoan@mv.nc.change.if.hi\endcsname{\ensuremath{-0.7}}
\expandafter\def\csname ptwoan@mv.nc.change.if.lo\endcsname{\ensuremath{-6.2}}
\expandafter\def\csname ptwoan@mv.nc.change.if.q\endcsname{\ensuremath{q = 0.019}}
\expandafter\def\csname ptwoan@mv.nc.change.math\endcsname{\ensuremath{+11.4}}
\expandafter\def\csname ptwoan@mv.nc.change.math.ci\endcsname{\ensuremath{[+8.7, +14.3]}}
\expandafter\def\csname ptwoan@mv.nc.change.math.hi\endcsname{\ensuremath{+14.3}}
\expandafter\def\csname ptwoan@mv.nc.change.math.lo\endcsname{\ensuremath{+8.7}}
\expandafter\def\csname ptwoan@mv.nc.change.math.q\endcsname{\ensuremath{q = 0.001}}
\expandafter\def\csname ptwoan@mv.nc.change.nonmath\endcsname{\ensuremath{+4.9}}
\expandafter\def\csname ptwoan@mv.nc.change.nonmath.ci\endcsname{\ensuremath{[+1.4, +8.2]}}
\expandafter\def\csname ptwoan@mv.nc.change.nonmath.hi\endcsname{\ensuremath{+8.2}}
\expandafter\def\csname ptwoan@mv.nc.change.nonmath.lo\endcsname{\ensuremath{+1.4}}
\expandafter\def\csname ptwoan@mv.nc.change.nonmath.q\endcsname{\ensuremath{q = 0.008}}
\expandafter\def\csname ptwoan@mv.nc.change.sci\endcsname{\ensuremath{+5.8}}
\expandafter\def\csname ptwoan@mv.nc.change.sci.ci\endcsname{\ensuremath{[+1.9, +9.8]}}
\expandafter\def\csname ptwoan@mv.nc.change.sci.hi\endcsname{\ensuremath{+9.8}}
\expandafter\def\csname ptwoan@mv.nc.change.sci.lo\endcsname{\ensuremath{+1.9}}
\expandafter\def\csname ptwoan@mv.nc.change.sci.q\endcsname{\ensuremath{q = 0.028}}
\expandafter\def\csname ptwoan@mv.nc.cutoff.a24\endcsname{0.0}
\expandafter\def\csname ptwoan@mv.nc.cutoff.a25\endcsname{0.0}
\expandafter\def\csname ptwoan@mv.nc.cutoff.amc\endcsname{0.0}
\expandafter\def\csname ptwoan@mv.nc.cutoff.gpqa\endcsname{0.0}
\expandafter\def\csname ptwoan@mv.nc.cutoff.gsm8k\endcsname{0.8}
\expandafter\def\csname ptwoan@mv.nc.cutoff.he\endcsname{21.5}
\expandafter\def\csname ptwoan@mv.nc.cutoff.ife\endcsname{1.4}
\expandafter\def\csname ptwoan@mv.nc.cutoff.jee\endcsname{0.0}
\expandafter\def\csname ptwoan@mv.nc.cutoff.lcb\endcsname{66.3}
\expandafter\def\csname ptwoan@mv.nc.cutoff.m500\endcsname{0.0}
\expandafter\def\csname ptwoan@mv.nc.cutoff.mbpp\endcsname{32.7}
\expandafter\def\csname ptwoan@mv.nc.noanswer.a24\endcsname{28.9}
\expandafter\def\csname ptwoan@mv.nc.noanswer.a25\endcsname{40.0}
\expandafter\def\csname ptwoan@mv.nc.noanswer.amc\endcsname{22.5}
\expandafter\def\csname ptwoan@mv.nc.noanswer.jee\endcsname{18.3}
\expandafter\def\csname ptwoan@mv.nc.noanswer.m500\endcsname{7.1}
\expandafter\def\csname ptwoan@mv.nc.nocode.he\endcsname{4.9}
\expandafter\def\csname ptwoan@mv.nc.nocode.lcb\endcsname{27.1}
\expandafter\def\csname ptwoan@mv.nc.nocode.mbpp\endcsname{9.7}
\expandafter\def\csname ptwoan@mv.ot3.change.avg\endcsname{\ensuremath{+7.6}}
\expandafter\def\csname ptwoan@mv.ot3.change.avg.ci\endcsname{\ensuremath{[+5.2, +10.0]}}
\expandafter\def\csname ptwoan@mv.ot3.change.avg.hi\endcsname{\ensuremath{+10.0}}
\expandafter\def\csname ptwoan@mv.ot3.change.avg.lo\endcsname{\ensuremath{+5.2}}
\expandafter\def\csname ptwoan@mv.ot3.change.avg.q\endcsname{\ensuremath{q < 0.001}}
\expandafter\def\csname ptwoan@mv.ot3.change.code\endcsname{\ensuremath{+4.3}}
\expandafter\def\csname ptwoan@mv.ot3.change.code.ci\endcsname{\ensuremath{[-1.7, +10.6]}}
\expandafter\def\csname ptwoan@mv.ot3.change.code.hi\endcsname{\ensuremath{+10.6}}
\expandafter\def\csname ptwoan@mv.ot3.change.code.lo\endcsname{\ensuremath{-1.7}}
\expandafter\def\csname ptwoan@mv.ot3.change.code.q\endcsname{\ensuremath{q = 0.241}}
\expandafter\def\csname ptwoan@mv.ot3.change.if\endcsname{\ensuremath{-5.7}}
\expandafter\def\csname ptwoan@mv.ot3.change.if.ci\endcsname{\ensuremath{[-8.8, -2.9]}}
\expandafter\def\csname ptwoan@mv.ot3.change.if.hi\endcsname{\ensuremath{-2.9}}
\expandafter\def\csname ptwoan@mv.ot3.change.if.lo\endcsname{\ensuremath{-8.8}}
\expandafter\def\csname ptwoan@mv.ot3.change.if.q\endcsname{\ensuremath{q < 0.001}}
\expandafter\def\csname ptwoan@mv.ot3.change.math\endcsname{\ensuremath{+13.2}}
\expandafter\def\csname ptwoan@mv.ot3.change.math.ci\endcsname{\ensuremath{[+9.8, +16.7]}}
\expandafter\def\csname ptwoan@mv.ot3.change.math.hi\endcsname{\ensuremath{+16.7}}
\expandafter\def\csname ptwoan@mv.ot3.change.math.lo\endcsname{\ensuremath{+9.8}}
\expandafter\def\csname ptwoan@mv.ot3.change.math.q\endcsname{\ensuremath{q = 0.001}}
\expandafter\def\csname ptwoan@mv.ot3.change.nonmath\endcsname{\ensuremath{+3.0}}
\expandafter\def\csname ptwoan@mv.ot3.change.nonmath.ci\endcsname{\ensuremath{[-0.4, +6.6]}}
\expandafter\def\csname ptwoan@mv.ot3.change.nonmath.hi\endcsname{\ensuremath{+6.6}}
\expandafter\def\csname ptwoan@mv.ot3.change.nonmath.lo\endcsname{\ensuremath{-0.4}}
\expandafter\def\csname ptwoan@mv.ot3.change.nonmath.q\endcsname{\ensuremath{q = 0.118}}
\expandafter\def\csname ptwoan@mv.ot3.change.sci\endcsname{\ensuremath{+5.4}}
\expandafter\def\csname ptwoan@mv.ot3.change.sci.ci\endcsname{\ensuremath{[+1.4, +9.3]}}
\expandafter\def\csname ptwoan@mv.ot3.change.sci.hi\endcsname{\ensuremath{+9.3}}
\expandafter\def\csname ptwoan@mv.ot3.change.sci.lo\endcsname{\ensuremath{+1.4}}
\expandafter\def\csname ptwoan@mv.ot3.change.sci.q\endcsname{\ensuremath{q = 0.029}}
\expandafter\def\csname ptwoan@mv.ot3.cutoff.a24\endcsname{77.8}
\expandafter\def\csname ptwoan@mv.ot3.cutoff.a25\endcsname{57.8}
\expandafter\def\csname ptwoan@mv.ot3.cutoff.amc\endcsname{40.0}
\expandafter\def\csname ptwoan@mv.ot3.cutoff.gpqa\endcsname{32.2}
\expandafter\def\csname ptwoan@mv.ot3.cutoff.gsm8k\endcsname{0.3}
\expandafter\def\csname ptwoan@mv.ot3.cutoff.he\endcsname{38.2}
\expandafter\def\csname ptwoan@mv.ot3.cutoff.ife\endcsname{21.5}
\expandafter\def\csname ptwoan@mv.ot3.cutoff.jee\endcsname{46.9}
\expandafter\def\csname ptwoan@mv.ot3.cutoff.lcb\endcsname{80.6}
\expandafter\def\csname ptwoan@mv.ot3.cutoff.m500\endcsname{18.1}
\expandafter\def\csname ptwoan@mv.ot3.cutoff.mbpp\endcsname{42.9}
\expandafter\def\csname ptwoan@mv.ot3.noanswer.a24\endcsname{71.1}
\expandafter\def\csname ptwoan@mv.ot3.noanswer.a25\endcsname{52.2}
\expandafter\def\csname ptwoan@mv.ot3.noanswer.amc\endcsname{35.0}
\expandafter\def\csname ptwoan@mv.ot3.noanswer.jee\endcsname{39.7}
\expandafter\def\csname ptwoan@mv.ot3.noanswer.m500\endcsname{15.2}
\expandafter\def\csname ptwoan@mv.ot3.nocode.he\endcsname{4.3}
\expandafter\def\csname ptwoan@mv.ot3.nocode.lcb\endcsname{32.6}
\expandafter\def\csname ptwoan@mv.ot3.nocode.mbpp\endcsname{5.4}
\expandafter\def\csname ptwoan@mv.sft-ar.change.code\endcsname{\ensuremath{+7.1}}
\expandafter\def\csname ptwoan@mv.sft-ar.change.code.ci\endcsname{\ensuremath{[+0.6, +13.0]}}
\expandafter\def\csname ptwoan@mv.sft-ar.change.code.hi\endcsname{\ensuremath{+13.0}}
\expandafter\def\csname ptwoan@mv.sft-ar.change.code.lo\endcsname{\ensuremath{+0.6}}
\expandafter\def\csname ptwoan@mv.sft-ar.change.code.q\endcsname{\ensuremath{q = 0.058}}
\expandafter\def\csname ptwoan@mv.sft-ar.change.if\endcsname{\ensuremath{-12.4}}
\expandafter\def\csname ptwoan@mv.sft-ar.change.if.ci\endcsname{\ensuremath{[-16.3, -8.4]}}
\expandafter\def\csname ptwoan@mv.sft-ar.change.if.hi\endcsname{\ensuremath{-8.4}}
\expandafter\def\csname ptwoan@mv.sft-ar.change.if.lo\endcsname{\ensuremath{-16.3}}
\expandafter\def\csname ptwoan@mv.sft-ar.change.if.q\endcsname{\ensuremath{q < 0.001}}
\expandafter\def\csname ptwoan@mv.sft-ar.change.math\endcsname{\ensuremath{+22.0}}
\expandafter\def\csname ptwoan@mv.sft-ar.change.math.ci\endcsname{\ensuremath{[+18.1, +26.0]}}
\expandafter\def\csname ptwoan@mv.sft-ar.change.math.hi\endcsname{\ensuremath{+26.0}}
\expandafter\def\csname ptwoan@mv.sft-ar.change.math.lo\endcsname{\ensuremath{+18.1}}
\expandafter\def\csname ptwoan@mv.sft-ar.change.math.q\endcsname{\ensuremath{q = 0.001}}
\expandafter\def\csname ptwoan@mv.sft-ar.change.nonmath\endcsname{\ensuremath{+3.4}}
\expandafter\def\csname ptwoan@mv.sft-ar.change.nonmath.ci\endcsname{\ensuremath{[+0.0, +6.8]}}
\expandafter\def\csname ptwoan@mv.sft-ar.change.nonmath.hi\endcsname{\ensuremath{+6.8}}
\expandafter\def\csname ptwoan@mv.sft-ar.change.nonmath.lo\endcsname{\ensuremath{+0.0}}
\expandafter\def\csname ptwoan@mv.sft-ar.change.nonmath.q\endcsname{\ensuremath{q = 0.087}}
\expandafter\def\csname ptwoan@mv.sft-ar.change.sci\endcsname{\ensuremath{+5.9}}
\expandafter\def\csname ptwoan@mv.sft-ar.change.sci.ci\endcsname{\ensuremath{[+1.9, +9.8]}}
\expandafter\def\csname ptwoan@mv.sft-ar.change.sci.hi\endcsname{\ensuremath{+9.8}}
\expandafter\def\csname ptwoan@mv.sft-ar.change.sci.lo\endcsname{\ensuremath{+1.9}}
\expandafter\def\csname ptwoan@mv.sft-ar.change.sci.q\endcsname{\ensuremath{q = 0.013}}
\expandafter\def\csname ptwoan@mv.sft-ar.cutoff.a24\endcsname{0.0}
\expandafter\def\csname ptwoan@mv.sft-ar.cutoff.a25\endcsname{0.0}
\expandafter\def\csname ptwoan@mv.sft-ar.cutoff.amc\endcsname{0.0}
\expandafter\def\csname ptwoan@mv.sft-ar.cutoff.gpqa\endcsname{0.0}
\expandafter\def\csname ptwoan@mv.sft-ar.cutoff.gsm8k\endcsname{2.0}
\expandafter\def\csname ptwoan@mv.sft-ar.cutoff.he\endcsname{23.2}
\expandafter\def\csname ptwoan@mv.sft-ar.cutoff.ife\endcsname{12.5}
\expandafter\def\csname ptwoan@mv.sft-ar.cutoff.jee\endcsname{0.0}
\expandafter\def\csname ptwoan@mv.sft-ar.cutoff.lcb\endcsname{63.4}
\expandafter\def\csname ptwoan@mv.sft-ar.cutoff.m500\endcsname{0.0}
\expandafter\def\csname ptwoan@mv.sft-ar.cutoff.mbpp\endcsname{38.9}
\expandafter\def\csname ptwoan@mv.sft-ar.noanswer.a24\endcsname{44.4}
\expandafter\def\csname ptwoan@mv.sft-ar.noanswer.a25\endcsname{35.6}
\expandafter\def\csname ptwoan@mv.sft-ar.noanswer.amc\endcsname{23.3}
\expandafter\def\csname ptwoan@mv.sft-ar.noanswer.jee\endcsname{15.1}
\expandafter\def\csname ptwoan@mv.sft-ar.noanswer.m500\endcsname{7.6}
\expandafter\def\csname ptwoan@mv.sft-ar.nocode.he\endcsname{8.7}
\expandafter\def\csname ptwoan@mv.sft-ar.nocode.lcb\endcsname{26.9}
\expandafter\def\csname ptwoan@mv.sft-ar.nocode.mbpp\endcsname{11.1}
\expandafter\def\csname ptwoan@mv.sft-nc.change.code\endcsname{\ensuremath{+7.4}}
\expandafter\def\csname ptwoan@mv.sft-nc.change.code.ci\endcsname{\ensuremath{[+1.3, +13.5]}}
\expandafter\def\csname ptwoan@mv.sft-nc.change.code.hi\endcsname{\ensuremath{+13.5}}
\expandafter\def\csname ptwoan@mv.sft-nc.change.code.lo\endcsname{\ensuremath{+1.3}}
\expandafter\def\csname ptwoan@mv.sft-nc.change.code.q\endcsname{\ensuremath{q = 0.038}}
\expandafter\def\csname ptwoan@mv.sft-nc.change.if\endcsname{\ensuremath{-9.9}}
\expandafter\def\csname ptwoan@mv.sft-nc.change.if.ci\endcsname{\ensuremath{[-13.6, -6.2]}}
\expandafter\def\csname ptwoan@mv.sft-nc.change.if.hi\endcsname{\ensuremath{-6.2}}
\expandafter\def\csname ptwoan@mv.sft-nc.change.if.lo\endcsname{\ensuremath{-13.6}}
\expandafter\def\csname ptwoan@mv.sft-nc.change.if.q\endcsname{\ensuremath{q < 0.001}}
\expandafter\def\csname ptwoan@mv.sft-nc.change.math\endcsname{\ensuremath{+25.4}}
\expandafter\def\csname ptwoan@mv.sft-nc.change.math.ci\endcsname{\ensuremath{[+21.5, +29.7]}}
\expandafter\def\csname ptwoan@mv.sft-nc.change.math.hi\endcsname{\ensuremath{+29.7}}
\expandafter\def\csname ptwoan@mv.sft-nc.change.math.lo\endcsname{\ensuremath{+21.5}}
\expandafter\def\csname ptwoan@mv.sft-nc.change.math.q\endcsname{\ensuremath{q = 0.001}}
\expandafter\def\csname ptwoan@mv.sft-nc.change.nonmath\endcsname{\ensuremath{+4.4}}
\expandafter\def\csname ptwoan@mv.sft-nc.change.nonmath.ci\endcsname{\ensuremath{[+0.8, +7.6]}}
\expandafter\def\csname ptwoan@mv.sft-nc.change.nonmath.hi\endcsname{\ensuremath{+7.6}}
\expandafter\def\csname ptwoan@mv.sft-nc.change.nonmath.lo\endcsname{\ensuremath{+0.8}}
\expandafter\def\csname ptwoan@mv.sft-nc.change.nonmath.q\endcsname{\ensuremath{q = 0.028}}
\expandafter\def\csname ptwoan@mv.sft-nc.change.sci\endcsname{\ensuremath{+6.9}}
\expandafter\def\csname ptwoan@mv.sft-nc.change.sci.ci\endcsname{\ensuremath{[+3.0, +10.7]}}
\expandafter\def\csname ptwoan@mv.sft-nc.change.sci.hi\endcsname{\ensuremath{+10.7}}
\expandafter\def\csname ptwoan@mv.sft-nc.change.sci.lo\endcsname{\ensuremath{+3.0}}
\expandafter\def\csname ptwoan@mv.sft-nc.change.sci.q\endcsname{\ensuremath{q = 0.005}}
\expandafter\def\csname ptwoan@mv.sft-nc.cutoff.a24\endcsname{0.0}
\expandafter\def\csname ptwoan@mv.sft-nc.cutoff.a25\endcsname{0.0}
\expandafter\def\csname ptwoan@mv.sft-nc.cutoff.amc\endcsname{0.0}
\expandafter\def\csname ptwoan@mv.sft-nc.cutoff.gpqa\endcsname{0.0}
\expandafter\def\csname ptwoan@mv.sft-nc.cutoff.gsm8k\endcsname{3.2}
\expandafter\def\csname ptwoan@mv.sft-nc.cutoff.he\endcsname{22.0}
\expandafter\def\csname ptwoan@mv.sft-nc.cutoff.ife\endcsname{7.7}
\expandafter\def\csname ptwoan@mv.sft-nc.cutoff.jee\endcsname{0.0}
\expandafter\def\csname ptwoan@mv.sft-nc.cutoff.lcb\endcsname{66.0}
\expandafter\def\csname ptwoan@mv.sft-nc.cutoff.m500\endcsname{0.0}
\expandafter\def\csname ptwoan@mv.sft-nc.cutoff.mbpp\endcsname{33.3}
\expandafter\def\csname ptwoan@mv.sft-nc.noanswer.a24\endcsname{42.2}
\expandafter\def\csname ptwoan@mv.sft-nc.noanswer.a25\endcsname{42.2}
\expandafter\def\csname ptwoan@mv.sft-nc.noanswer.amc\endcsname{20.0}
\expandafter\def\csname ptwoan@mv.sft-nc.noanswer.jee\endcsname{18.5}
\expandafter\def\csname ptwoan@mv.sft-nc.noanswer.m500\endcsname{7.6}
\expandafter\def\csname ptwoan@mv.sft-nc.nocode.he\endcsname{6.1}
\expandafter\def\csname ptwoan@mv.sft-nc.nocode.lcb\endcsname{25.0}
\expandafter\def\csname ptwoan@mv.sft-nc.nocode.mbpp\endcsname{8.9}
\expandafter\def\csname ptwoan@mv.sft-ot3.change.avg\endcsname{\ensuremath{+10.7}}
\expandafter\def\csname ptwoan@mv.sft-ot3.change.avg.ci\endcsname{\ensuremath{[+8.2, +13.2]}}
\expandafter\def\csname ptwoan@mv.sft-ot3.change.avg.hi\endcsname{\ensuremath{+13.2}}
\expandafter\def\csname ptwoan@mv.sft-ot3.change.avg.lo\endcsname{\ensuremath{+8.2}}
\expandafter\def\csname ptwoan@mv.sft-ot3.change.avg.q\endcsname{\ensuremath{q < 0.001}}
\expandafter\def\csname ptwoan@mv.sft-ot3.change.code\endcsname{\ensuremath{+2.4}}
\expandafter\def\csname ptwoan@mv.sft-ot3.change.code.ci\endcsname{\ensuremath{[-3.8, +8.6]}}
\expandafter\def\csname ptwoan@mv.sft-ot3.change.code.hi\endcsname{\ensuremath{+8.6}}
\expandafter\def\csname ptwoan@mv.sft-ot3.change.code.lo\endcsname{\ensuremath{-3.8}}
\expandafter\def\csname ptwoan@mv.sft-ot3.change.code.q\endcsname{\ensuremath{q = 0.550}}
\expandafter\def\csname ptwoan@mv.sft-ot3.change.if\endcsname{\ensuremath{-11.9}}
\expandafter\def\csname ptwoan@mv.sft-ot3.change.if.ci\endcsname{\ensuremath{[-16.1, -8.1]}}
\expandafter\def\csname ptwoan@mv.sft-ot3.change.if.hi\endcsname{\ensuremath{-8.1}}
\expandafter\def\csname ptwoan@mv.sft-ot3.change.if.lo\endcsname{\ensuremath{-16.1}}
\expandafter\def\csname ptwoan@mv.sft-ot3.change.if.q\endcsname{\ensuremath{q < 0.001}}
\expandafter\def\csname ptwoan@mv.sft-ot3.change.math\endcsname{\ensuremath{+21.9}}
\expandafter\def\csname ptwoan@mv.sft-ot3.change.math.ci\endcsname{\ensuremath{[+18.0, +26.2]}}
\expandafter\def\csname ptwoan@mv.sft-ot3.change.math.hi\endcsname{\ensuremath{+26.2}}
\expandafter\def\csname ptwoan@mv.sft-ot3.change.math.lo\endcsname{\ensuremath{+18.0}}
\expandafter\def\csname ptwoan@mv.sft-ot3.change.math.q\endcsname{\ensuremath{q = 0.001}}
\expandafter\def\csname ptwoan@mv.sft-ot3.change.nonmath\endcsname{\ensuremath{+1.3}}
\expandafter\def\csname ptwoan@mv.sft-ot3.change.nonmath.ci\endcsname{\ensuremath{[-2.2, +4.5]}}
\expandafter\def\csname ptwoan@mv.sft-ot3.change.nonmath.hi\endcsname{\ensuremath{+4.5}}
\expandafter\def\csname ptwoan@mv.sft-ot3.change.nonmath.lo\endcsname{\ensuremath{-2.2}}
\expandafter\def\csname ptwoan@mv.sft-ot3.change.nonmath.q\endcsname{\ensuremath{q = 0.524}}
\expandafter\def\csname ptwoan@mv.sft-ot3.change.sci\endcsname{\ensuremath{+6.2}}
\expandafter\def\csname ptwoan@mv.sft-ot3.change.sci.ci\endcsname{\ensuremath{[+2.2, +10.0]}}
\expandafter\def\csname ptwoan@mv.sft-ot3.change.sci.hi\endcsname{\ensuremath{+10.0}}
\expandafter\def\csname ptwoan@mv.sft-ot3.change.sci.lo\endcsname{\ensuremath{+2.2}}
\expandafter\def\csname ptwoan@mv.sft-ot3.change.sci.q\endcsname{\ensuremath{q = 0.010}}
\expandafter\def\csname ptwoan@mv.sft-ot3.cutoff.a24\endcsname{70.0}
\expandafter\def\csname ptwoan@mv.sft-ot3.cutoff.a25\endcsname{65.6}
\expandafter\def\csname ptwoan@mv.sft-ot3.cutoff.amc\endcsname{36.7}
\expandafter\def\csname ptwoan@mv.sft-ot3.cutoff.gpqa\endcsname{31.3}
\expandafter\def\csname ptwoan@mv.sft-ot3.cutoff.gsm8k\endcsname{3.8}
\expandafter\def\csname ptwoan@mv.sft-ot3.cutoff.he\endcsname{22.8}
\expandafter\def\csname ptwoan@mv.sft-ot3.cutoff.ife\endcsname{17.4}
\expandafter\def\csname ptwoan@mv.sft-ot3.cutoff.jee\endcsname{47.0}
\expandafter\def\csname ptwoan@mv.sft-ot3.cutoff.lcb\endcsname{80.6}
\expandafter\def\csname ptwoan@mv.sft-ot3.cutoff.m500\endcsname{15.9}
\expandafter\def\csname ptwoan@mv.sft-ot3.cutoff.mbpp\endcsname{42.2}
\expandafter\def\csname ptwoan@mv.sft-ot3.noanswer.a24\endcsname{65.6}
\expandafter\def\csname ptwoan@mv.sft-ot3.noanswer.a25\endcsname{58.9}
\expandafter\def\csname ptwoan@mv.sft-ot3.noanswer.amc\endcsname{30.8}
\expandafter\def\csname ptwoan@mv.sft-ot3.noanswer.jee\endcsname{38.9}
\expandafter\def\csname ptwoan@mv.sft-ot3.noanswer.m500\endcsname{13.0}
\expandafter\def\csname ptwoan@mv.sft-ot3.nocode.he\endcsname{5.3}
\expandafter\def\csname ptwoan@mv.sft-ot3.nocode.lcb\endcsname{33.6}
\expandafter\def\csname ptwoan@mv.sft-ot3.nocode.mbpp\endcsname{7.0}
\expandafter\def\csname ptwoan@mv.sft-sr.change.code\endcsname{\ensuremath{-8.2}}
\expandafter\def\csname ptwoan@mv.sft-sr.change.code.ci\endcsname{\ensuremath{[-13.9, -2.5]}}
\expandafter\def\csname ptwoan@mv.sft-sr.change.code.hi\endcsname{\ensuremath{-2.5}}
\expandafter\def\csname ptwoan@mv.sft-sr.change.code.lo\endcsname{\ensuremath{-13.9}}
\expandafter\def\csname ptwoan@mv.sft-sr.change.code.q\endcsname{\ensuremath{q = 0.022}}
\expandafter\def\csname ptwoan@mv.sft-sr.change.if\endcsname{\ensuremath{-12.8}}
\expandafter\def\csname ptwoan@mv.sft-sr.change.if.ci\endcsname{\ensuremath{[-16.9, -8.5]}}
\expandafter\def\csname ptwoan@mv.sft-sr.change.if.hi\endcsname{\ensuremath{-8.5}}
\expandafter\def\csname ptwoan@mv.sft-sr.change.if.lo\endcsname{\ensuremath{-16.9}}
\expandafter\def\csname ptwoan@mv.sft-sr.change.if.q\endcsname{\ensuremath{q < 0.001}}
\expandafter\def\csname ptwoan@mv.sft-sr.change.math\endcsname{\ensuremath{+13.5}}
\expandafter\def\csname ptwoan@mv.sft-sr.change.math.ci\endcsname{\ensuremath{[+10.9, +16.7]}}
\expandafter\def\csname ptwoan@mv.sft-sr.change.math.hi\endcsname{\ensuremath{+16.7}}
\expandafter\def\csname ptwoan@mv.sft-sr.change.math.lo\endcsname{\ensuremath{+10.9}}
\expandafter\def\csname ptwoan@mv.sft-sr.change.math.q\endcsname{\ensuremath{q = 0.001}}
\expandafter\def\csname ptwoan@mv.sft-sr.change.nonmath\endcsname{\ensuremath{-6.2}}
\expandafter\def\csname ptwoan@mv.sft-sr.change.nonmath.ci\endcsname{\ensuremath{[-9.3, -2.9]}}
\expandafter\def\csname ptwoan@mv.sft-sr.change.nonmath.hi\endcsname{\ensuremath{-2.9}}
\expandafter\def\csname ptwoan@mv.sft-sr.change.nonmath.lo\endcsname{\ensuremath{-9.3}}
\expandafter\def\csname ptwoan@mv.sft-sr.change.nonmath.q\endcsname{\ensuremath{q = 0.002}}
\expandafter\def\csname ptwoan@mv.sft-sr.change.sci\endcsname{\ensuremath{+0.1}}
\expandafter\def\csname ptwoan@mv.sft-sr.change.sci.ci\endcsname{\ensuremath{[-4.0, +4.3]}}
\expandafter\def\csname ptwoan@mv.sft-sr.change.sci.hi\endcsname{\ensuremath{+4.3}}
\expandafter\def\csname ptwoan@mv.sft-sr.change.sci.lo\endcsname{\ensuremath{-4.0}}
\expandafter\def\csname ptwoan@mv.sft-sr.change.sci.q\endcsname{\ensuremath{q = 0.980}}
\expandafter\def\csname ptwoan@mv.sft-sr.cutoff.a24\endcsname{0.0}
\expandafter\def\csname ptwoan@mv.sft-sr.cutoff.a25\endcsname{0.0}
\expandafter\def\csname ptwoan@mv.sft-sr.cutoff.amc\endcsname{0.0}
\expandafter\def\csname ptwoan@mv.sft-sr.cutoff.gpqa\endcsname{0.0}
\expandafter\def\csname ptwoan@mv.sft-sr.cutoff.gsm8k\endcsname{6.4}
\expandafter\def\csname ptwoan@mv.sft-sr.cutoff.he\endcsname{25.2}
\expandafter\def\csname ptwoan@mv.sft-sr.cutoff.ife\endcsname{54.7}
\expandafter\def\csname ptwoan@mv.sft-sr.cutoff.jee\endcsname{0.0}
\expandafter\def\csname ptwoan@mv.sft-sr.cutoff.lcb\endcsname{73.2}
\expandafter\def\csname ptwoan@mv.sft-sr.cutoff.m500\endcsname{0.0}
\expandafter\def\csname ptwoan@mv.sft-sr.cutoff.mbpp\endcsname{36.5}
\expandafter\def\csname ptwoan@mv.sft-sr.noanswer.a24\endcsname{77.8}
\expandafter\def\csname ptwoan@mv.sft-sr.noanswer.a25\endcsname{74.4}
\expandafter\def\csname ptwoan@mv.sft-sr.noanswer.amc\endcsname{40.8}
\expandafter\def\csname ptwoan@mv.sft-sr.noanswer.jee\endcsname{44.2}
\expandafter\def\csname ptwoan@mv.sft-sr.noanswer.m500\endcsname{20.6}
\expandafter\def\csname ptwoan@mv.sft-sr.nocode.he\endcsname{6.9}
\expandafter\def\csname ptwoan@mv.sft-sr.nocode.lcb\endcsname{41.9}
\expandafter\def\csname ptwoan@mv.sft-sr.nocode.mbpp\endcsname{15.1}
\expandafter\def\csname ptwoan@mv.sft.change.avg\endcsname{\ensuremath{-4.5}}
\expandafter\def\csname ptwoan@mv.sft.change.avg.ci\endcsname{\ensuremath{[-6.6, -2.5]}}
\expandafter\def\csname ptwoan@mv.sft.change.avg.hi\endcsname{\ensuremath{-2.5}}
\expandafter\def\csname ptwoan@mv.sft.change.avg.lo\endcsname{\ensuremath{-6.6}}
\expandafter\def\csname ptwoan@mv.sft.change.avg.q\endcsname{\ensuremath{q < 0.001}}
\expandafter\def\csname ptwoan@mv.sft.change.code\endcsname{\ensuremath{-0.1}}
\expandafter\def\csname ptwoan@mv.sft.change.code.ci\endcsname{\ensuremath{[-6.1, +6.1]}}
\expandafter\def\csname ptwoan@mv.sft.change.code.hi\endcsname{\ensuremath{+6.1}}
\expandafter\def\csname ptwoan@mv.sft.change.code.lo\endcsname{\ensuremath{-6.1}}
\expandafter\def\csname ptwoan@mv.sft.change.code.q\endcsname{\ensuremath{q = 0.998}}
\expandafter\def\csname ptwoan@mv.sft.change.if\endcsname{\ensuremath{+7.4}}
\expandafter\def\csname ptwoan@mv.sft.change.if.ci\endcsname{\ensuremath{[+4.3, +10.6]}}
\expandafter\def\csname ptwoan@mv.sft.change.if.hi\endcsname{\ensuremath{+10.6}}
\expandafter\def\csname ptwoan@mv.sft.change.if.lo\endcsname{\ensuremath{+4.3}}
\expandafter\def\csname ptwoan@mv.sft.change.if.q\endcsname{\ensuremath{q < 0.001}}
\expandafter\def\csname ptwoan@mv.sft.change.math\endcsname{\ensuremath{-10.9}}
\expandafter\def\csname ptwoan@mv.sft.change.math.ci\endcsname{\ensuremath{[-13.7, -8.2]}}
\expandafter\def\csname ptwoan@mv.sft.change.math.hi\endcsname{\ensuremath{-8.2}}
\expandafter\def\csname ptwoan@mv.sft.change.math.lo\endcsname{\ensuremath{-13.7}}
\expandafter\def\csname ptwoan@mv.sft.change.math.q\endcsname{\ensuremath{q = 0.001}}
\expandafter\def\csname ptwoan@mv.sft.change.nonmath\endcsname{\ensuremath{+0.8}}
\expandafter\def\csname ptwoan@mv.sft.change.nonmath.ci\endcsname{\ensuremath{[-2.2, +3.9]}}
\expandafter\def\csname ptwoan@mv.sft.change.nonmath.hi\endcsname{\ensuremath{+3.9}}
\expandafter\def\csname ptwoan@mv.sft.change.nonmath.lo\endcsname{\ensuremath{-2.2}}
\expandafter\def\csname ptwoan@mv.sft.change.nonmath.q\endcsname{\ensuremath{q = 0.661}}
\expandafter\def\csname ptwoan@mv.sft.change.sci\endcsname{\ensuremath{-1.2}}
\expandafter\def\csname ptwoan@mv.sft.change.sci.ci\endcsname{\ensuremath{[-3.4, +1.0]}}
\expandafter\def\csname ptwoan@mv.sft.change.sci.hi\endcsname{\ensuremath{+1.0}}
\expandafter\def\csname ptwoan@mv.sft.change.sci.lo\endcsname{\ensuremath{-3.4}}
\expandafter\def\csname ptwoan@mv.sft.change.sci.q\endcsname{\ensuremath{q = 0.507}}
\expandafter\def\csname ptwoan@mv.sft.cutoff.a24\endcsname{0.0}
\expandafter\def\csname ptwoan@mv.sft.cutoff.a25\endcsname{10.0}
\expandafter\def\csname ptwoan@mv.sft.cutoff.amc\endcsname{1.7}
\expandafter\def\csname ptwoan@mv.sft.cutoff.gpqa\endcsname{0.0}
\expandafter\def\csname ptwoan@mv.sft.cutoff.gsm8k\endcsname{0.5}
\expandafter\def\csname ptwoan@mv.sft.cutoff.he\endcsname{0.9}
\expandafter\def\csname ptwoan@mv.sft.cutoff.ife\endcsname{3.7}
\expandafter\def\csname ptwoan@mv.sft.cutoff.jee\endcsname{0.5}
\expandafter\def\csname ptwoan@mv.sft.cutoff.lcb\endcsname{0.2}
\expandafter\def\csname ptwoan@mv.sft.cutoff.m500\endcsname{0.3}
\expandafter\def\csname ptwoan@mv.sft.cutoff.mbpp\endcsname{0.2}
\expandafter\def\csname ptwoan@mv.sft.noanswer.a24\endcsname{24.4}
\expandafter\def\csname ptwoan@mv.sft.noanswer.a25\endcsname{16.7}
\expandafter\def\csname ptwoan@mv.sft.noanswer.amc\endcsname{19.2}
\expandafter\def\csname ptwoan@mv.sft.noanswer.jee\endcsname{23.0}
\expandafter\def\csname ptwoan@mv.sft.noanswer.m500\endcsname{15.3}
\expandafter\def\csname ptwoan@mv.sft.nocode.lcb\endcsname{0.0}
\expandafter\def\csname ptwoan@mv.sr.change.code\endcsname{\ensuremath{-7.8}}
\expandafter\def\csname ptwoan@mv.sr.change.code.ci\endcsname{\ensuremath{[-13.7, -1.7]}}
\expandafter\def\csname ptwoan@mv.sr.change.code.hi\endcsname{\ensuremath{-1.7}}
\expandafter\def\csname ptwoan@mv.sr.change.code.lo\endcsname{\ensuremath{-13.7}}
\expandafter\def\csname ptwoan@mv.sr.change.code.q\endcsname{\ensuremath{q = 0.029}}
\expandafter\def\csname ptwoan@mv.sr.change.if\endcsname{\ensuremath{-5.0}}
\expandafter\def\csname ptwoan@mv.sr.change.if.ci\endcsname{\ensuremath{[-7.9, -2.2]}}
\expandafter\def\csname ptwoan@mv.sr.change.if.hi\endcsname{\ensuremath{-2.2}}
\expandafter\def\csname ptwoan@mv.sr.change.if.lo\endcsname{\ensuremath{-7.9}}
\expandafter\def\csname ptwoan@mv.sr.change.if.q\endcsname{\ensuremath{q = 0.002}}
\expandafter\def\csname ptwoan@mv.sr.change.math\endcsname{\ensuremath{+3.7}}
\expandafter\def\csname ptwoan@mv.sr.change.math.ci\endcsname{\ensuremath{[+1.1, +6.1]}}
\expandafter\def\csname ptwoan@mv.sr.change.math.hi\endcsname{\ensuremath{+6.1}}
\expandafter\def\csname ptwoan@mv.sr.change.math.lo\endcsname{\ensuremath{+1.1}}
\expandafter\def\csname ptwoan@mv.sr.change.math.q\endcsname{\ensuremath{q = 0.010}}
\expandafter\def\csname ptwoan@mv.sr.change.nonmath\endcsname{\ensuremath{-4.9}}
\expandafter\def\csname ptwoan@mv.sr.change.nonmath.ci\endcsname{\ensuremath{[-8.2, -1.5]}}
\expandafter\def\csname ptwoan@mv.sr.change.nonmath.hi\endcsname{\ensuremath{-1.5}}
\expandafter\def\csname ptwoan@mv.sr.change.nonmath.lo\endcsname{\ensuremath{-8.2}}
\expandafter\def\csname ptwoan@mv.sr.change.nonmath.q\endcsname{\ensuremath{q = 0.010}}
\expandafter\def\csname ptwoan@mv.sr.change.sci\endcsname{\ensuremath{-0.6}}
\expandafter\def\csname ptwoan@mv.sr.change.sci.ci\endcsname{\ensuremath{[-4.9, +3.7]}}
\expandafter\def\csname ptwoan@mv.sr.change.sci.hi\endcsname{\ensuremath{+3.7}}
\expandafter\def\csname ptwoan@mv.sr.change.sci.lo\endcsname{\ensuremath{-4.9}}
\expandafter\def\csname ptwoan@mv.sr.change.sci.q\endcsname{\ensuremath{q = 0.877}}
\expandafter\def\csname ptwoan@mv.sr.cutoff.a24\endcsname{0.0}
\expandafter\def\csname ptwoan@mv.sr.cutoff.a25\endcsname{0.0}
\expandafter\def\csname ptwoan@mv.sr.cutoff.amc\endcsname{0.0}
\expandafter\def\csname ptwoan@mv.sr.cutoff.gpqa\endcsname{0.0}
\expandafter\def\csname ptwoan@mv.sr.cutoff.gsm8k\endcsname{1.5}
\expandafter\def\csname ptwoan@mv.sr.cutoff.he\endcsname{17.3}
\expandafter\def\csname ptwoan@mv.sr.cutoff.ife\endcsname{50.9}
\expandafter\def\csname ptwoan@mv.sr.cutoff.jee\endcsname{0.0}
\expandafter\def\csname ptwoan@mv.sr.cutoff.lcb\endcsname{72.6}
\expandafter\def\csname ptwoan@mv.sr.cutoff.m500\endcsname{0.0}
\expandafter\def\csname ptwoan@mv.sr.cutoff.mbpp\endcsname{32.7}
\expandafter\def\csname ptwoan@mv.sr.noanswer.a24\endcsname{82.2}
\expandafter\def\csname ptwoan@mv.sr.noanswer.a25\endcsname{77.8}
\expandafter\def\csname ptwoan@mv.sr.noanswer.amc\endcsname{44.2}
\expandafter\def\csname ptwoan@mv.sr.noanswer.jee\endcsname{47.4}
\expandafter\def\csname ptwoan@mv.sr.noanswer.m500\endcsname{22.8}
\expandafter\def\csname ptwoan@mv.sr.nocode.he\endcsname{5.1}
\expandafter\def\csname ptwoan@mv.sr.nocode.lcb\endcsname{40.9}
\expandafter\def\csname ptwoan@mv.sr.nocode.mbpp\endcsname{12.1}
\expandafter\def\csname ptwoan@mvnoot3.base.cutoff.a24\endcsname{0.0}
\expandafter\def\csname ptwoan@mvnoot3.base.cutoff.a25\endcsname{0.0}
\expandafter\def\csname ptwoan@mvnoot3.base.cutoff.amc\endcsname{0.0}
\expandafter\def\csname ptwoan@mvnoot3.base.cutoff.gpqa\endcsname{0.0}
\expandafter\def\csname ptwoan@mvnoot3.base.cutoff.gsm8k\endcsname{0.1}
\expandafter\def\csname ptwoan@mvnoot3.base.cutoff.he\endcsname{0.0}
\expandafter\def\csname ptwoan@mvnoot3.base.cutoff.ife\endcsname{0.3}
\expandafter\def\csname ptwoan@mvnoot3.base.cutoff.jee\endcsname{0.0}
\expandafter\def\csname ptwoan@mvnoot3.base.cutoff.lcb\endcsname{0.1}
\expandafter\def\csname ptwoan@mvnoot3.base.cutoff.m500\endcsname{0.0}
\expandafter\def\csname ptwoan@mvnoot3.base.cutoff.mbpp\endcsname{0.0}
\expandafter\def\csname ptwoan@mvnoot3.base.noanswer.jee\endcsname{4.5}
\expandafter\def\csname ptwoan@mvnoot3.base.noanswer.m500\endcsname{6.1}
\expandafter\def\csname ptwoan@mvnoot3.base.nocode.he\endcsname{0.0}
\expandafter\def\csname ptwoan@mvnoot3.base.nocode.lcb\endcsname{0.0}
\expandafter\def\csname ptwoan@mvnoot3.base.nocode.mbpp\endcsname{0.0}
\expandafter\def\csname ptwoan@mvnoot3.ot3.change.code\endcsname{\ensuremath{+1.0}}
\expandafter\def\csname ptwoan@mvnoot3.ot3.change.code.ci\endcsname{\ensuremath{[-5.2, +6.9]}}
\expandafter\def\csname ptwoan@mvnoot3.ot3.change.code.hi\endcsname{\ensuremath{+6.9}}
\expandafter\def\csname ptwoan@mvnoot3.ot3.change.code.lo\endcsname{\ensuremath{-5.2}}
\expandafter\def\csname ptwoan@mvnoot3.ot3.change.code.q\endcsname{\ensuremath{q = 0.774}}
\expandafter\def\csname ptwoan@mvnoot3.ot3.change.if\endcsname{\ensuremath{-3.3}}
\expandafter\def\csname ptwoan@mvnoot3.ot3.change.if.ci\endcsname{\ensuremath{[-5.3, -1.2]}}
\expandafter\def\csname ptwoan@mvnoot3.ot3.change.if.hi\endcsname{\ensuremath{-1.2}}
\expandafter\def\csname ptwoan@mvnoot3.ot3.change.if.lo\endcsname{\ensuremath{-5.3}}
\expandafter\def\csname ptwoan@mvnoot3.ot3.change.if.q\endcsname{\ensuremath{q = 0.002}}
\expandafter\def\csname ptwoan@mvnoot3.ot3.change.math\endcsname{\ensuremath{+3.5}}
\expandafter\def\csname ptwoan@mvnoot3.ot3.change.math.ci\endcsname{\ensuremath{[+1.8, +5.6]}}
\expandafter\def\csname ptwoan@mvnoot3.ot3.change.math.hi\endcsname{\ensuremath{+5.6}}
\expandafter\def\csname ptwoan@mvnoot3.ot3.change.math.lo\endcsname{\ensuremath{+1.8}}
\expandafter\def\csname ptwoan@mvnoot3.ot3.change.math.q\endcsname{\ensuremath{q = 0.001}}
\expandafter\def\csname ptwoan@mvnoot3.ot3.change.nonmath\endcsname{\ensuremath{+0.2}}
\expandafter\def\csname ptwoan@mvnoot3.ot3.change.nonmath.ci\endcsname{\ensuremath{[-2.9, +3.2]}}
\expandafter\def\csname ptwoan@mvnoot3.ot3.change.nonmath.hi\endcsname{\ensuremath{+3.2}}
\expandafter\def\csname ptwoan@mvnoot3.ot3.change.nonmath.lo\endcsname{\ensuremath{-2.9}}
\expandafter\def\csname ptwoan@mvnoot3.ot3.change.nonmath.q\endcsname{\ensuremath{q = 0.906}}
\expandafter\def\csname ptwoan@mvnoot3.ot3.change.sci\endcsname{\ensuremath{+0.6}}
\expandafter\def\csname ptwoan@mvnoot3.ot3.change.sci.ci\endcsname{\ensuremath{[-1.1, +2.3]}}
\expandafter\def\csname ptwoan@mvnoot3.ot3.change.sci.hi\endcsname{\ensuremath{+2.3}}
\expandafter\def\csname ptwoan@mvnoot3.ot3.change.sci.lo\endcsname{\ensuremath{-1.1}}
\expandafter\def\csname ptwoan@mvnoot3.ot3.change.sci.q\endcsname{\ensuremath{q = 0.747}}
\expandafter\def\csname ptwoan@mvnoot3.ot3.cutoff.a24\endcsname{0.0}
\expandafter\def\csname ptwoan@mvnoot3.ot3.cutoff.a25\endcsname{0.0}
\expandafter\def\csname ptwoan@mvnoot3.ot3.cutoff.amc\endcsname{0.0}
\expandafter\def\csname ptwoan@mvnoot3.ot3.cutoff.gpqa\endcsname{0.0}
\expandafter\def\csname ptwoan@mvnoot3.ot3.cutoff.gsm8k\endcsname{0.4}
\expandafter\def\csname ptwoan@mvnoot3.ot3.cutoff.he\endcsname{0.0}
\expandafter\def\csname ptwoan@mvnoot3.ot3.cutoff.ife\endcsname{2.5}
\expandafter\def\csname ptwoan@mvnoot3.ot3.cutoff.jee\endcsname{0.0}
\expandafter\def\csname ptwoan@mvnoot3.ot3.cutoff.lcb\endcsname{26.1}
\expandafter\def\csname ptwoan@mvnoot3.ot3.cutoff.m500\endcsname{0.0}
\expandafter\def\csname ptwoan@mvnoot3.ot3.cutoff.mbpp\endcsname{0.2}
\expandafter\def\csname ptwoan@mvnoot3.ot3.noanswer.a24\endcsname{13.3}
\expandafter\def\csname ptwoan@mvnoot3.ot3.noanswer.a25\endcsname{8.9}
\expandafter\def\csname ptwoan@mvnoot3.ot3.noanswer.amc\endcsname{3.3}
\expandafter\def\csname ptwoan@mvnoot3.ot3.noanswer.jee\endcsname{19.4}
\expandafter\def\csname ptwoan@mvnoot3.ot3.noanswer.m500\endcsname{6.5}
\expandafter\def\csname ptwoan@mvnoot3.ot3.nocode.he\endcsname{0.0}
\expandafter\def\csname ptwoan@mvnoot3.ot3.nocode.lcb\endcsname{12.3}
\expandafter\def\csname ptwoan@mvnoot3.ot3.nocode.mbpp\endcsname{0.1}
\expandafter\def\csname ptwoan@nemotron.sft-ar.change.code\endcsname{\ensuremath{-0.5}}
\expandafter\def\csname ptwoan@nemotron.sft-ar.change.code.ci\endcsname{\ensuremath{[-2.1, +1.1]}}
\expandafter\def\csname ptwoan@nemotron.sft-ar.change.code.hi\endcsname{\ensuremath{+1.1}}
\expandafter\def\csname ptwoan@nemotron.sft-ar.change.code.lo\endcsname{\ensuremath{-2.1}}
\expandafter\def\csname ptwoan@nemotron.sft-ar.change.code.q\endcsname{\ensuremath{q = 0.572}}
\expandafter\def\csname ptwoan@nemotron.sft-ar.change.if\endcsname{\ensuremath{-10.8}}
\expandafter\def\csname ptwoan@nemotron.sft-ar.change.if.ci\endcsname{\ensuremath{[-14.0, -7.5]}}
\expandafter\def\csname ptwoan@nemotron.sft-ar.change.if.hi\endcsname{\ensuremath{-7.5}}
\expandafter\def\csname ptwoan@nemotron.sft-ar.change.if.lo\endcsname{\ensuremath{-14.0}}
\expandafter\def\csname ptwoan@nemotron.sft-ar.change.if.q\endcsname{\ensuremath{q < 0.001}}
\expandafter\def\csname ptwoan@nemotron.sft-ar.change.math\endcsname{\ensuremath{+0.0}}
\expandafter\def\csname ptwoan@nemotron.sft-ar.change.math.ci\endcsname{\ensuremath{[-0.9, +0.8]}}
\expandafter\def\csname ptwoan@nemotron.sft-ar.change.math.hi\endcsname{\ensuremath{+0.8}}
\expandafter\def\csname ptwoan@nemotron.sft-ar.change.math.lo\endcsname{\ensuremath{-0.9}}
\expandafter\def\csname ptwoan@nemotron.sft-ar.change.math.q\endcsname{\ensuremath{q = 0.949}}
\expandafter\def\csname ptwoan@nemotron.sft-ar.change.nonmath\endcsname{\ensuremath{-1.4}}
\expandafter\def\csname ptwoan@nemotron.sft-ar.change.nonmath.ci\endcsname{\ensuremath{[-2.7, -0.1]}}
\expandafter\def\csname ptwoan@nemotron.sft-ar.change.nonmath.hi\endcsname{\ensuremath{-0.1}}
\expandafter\def\csname ptwoan@nemotron.sft-ar.change.nonmath.lo\endcsname{\ensuremath{-2.7}}
\expandafter\def\csname ptwoan@nemotron.sft-ar.change.nonmath.q\endcsname{\ensuremath{q = 0.069}}
\expandafter\def\csname ptwoan@nemotron.sft-ar.change.sci\endcsname{\ensuremath{+2.1}}
\expandafter\def\csname ptwoan@nemotron.sft-ar.change.sci.ci\endcsname{\ensuremath{[-0.5, +4.8]}}
\expandafter\def\csname ptwoan@nemotron.sft-ar.change.sci.hi\endcsname{\ensuremath{+4.8}}
\expandafter\def\csname ptwoan@nemotron.sft-ar.change.sci.lo\endcsname{\ensuremath{-0.5}}
\expandafter\def\csname ptwoan@nemotron.sft-ar.change.sci.q\endcsname{\ensuremath{q = 0.308}}
\expandafter\def\csname ptwoan@nemotron.sft-ar.cutoff.a24\endcsname{12.2}
\expandafter\def\csname ptwoan@nemotron.sft-ar.cutoff.a25\endcsname{51.1}
\expandafter\def\csname ptwoan@nemotron.sft-ar.cutoff.amc\endcsname{15.8}
\expandafter\def\csname ptwoan@nemotron.sft-ar.cutoff.gpqa\endcsname{7.9}
\expandafter\def\csname ptwoan@nemotron.sft-ar.cutoff.gsm8k\endcsname{9.7}
\expandafter\def\csname ptwoan@nemotron.sft-ar.cutoff.he\endcsname{20.9}
\expandafter\def\csname ptwoan@nemotron.sft-ar.cutoff.ife\endcsname{23.7}
\expandafter\def\csname ptwoan@nemotron.sft-ar.cutoff.jee\endcsname{10.1}
\expandafter\def\csname ptwoan@nemotron.sft-ar.cutoff.lcb\endcsname{58.7}
\expandafter\def\csname ptwoan@nemotron.sft-ar.cutoff.m500\endcsname{12.9}
\expandafter\def\csname ptwoan@nemotron.sft-ar.cutoff.mbpp\endcsname{24.9}
\expandafter\def\csname ptwoan@nemotron.sft-ar.noanswer.a24\endcsname{8.9}
\expandafter\def\csname ptwoan@nemotron.sft-ar.noanswer.a25\endcsname{48.9}
\expandafter\def\csname ptwoan@nemotron.sft-ar.noanswer.amc\endcsname{10.8}
\expandafter\def\csname ptwoan@nemotron.sft-ar.noanswer.jee\endcsname{8.7}
\expandafter\def\csname ptwoan@nemotron.sft-ar.noanswer.m500\endcsname{11.1}
\expandafter\def\csname ptwoan@nemotron.sft-ar.nocode.he\endcsname{0.0}
\expandafter\def\csname ptwoan@nemotron.sft-ar.nocode.lcb\endcsname{59.3}
\expandafter\def\csname ptwoan@nemotron.sft-ar.nocode.mbpp\endcsname{24.4}
\expandafter\def\csname ptwoan@nemotron.sft-nc.change.code\endcsname{\ensuremath{-0.7}}
\expandafter\def\csname ptwoan@nemotron.sft-nc.change.code.ci\endcsname{\ensuremath{[-2.1, +0.9]}}
\expandafter\def\csname ptwoan@nemotron.sft-nc.change.code.hi\endcsname{\ensuremath{+0.9}}
\expandafter\def\csname ptwoan@nemotron.sft-nc.change.code.lo\endcsname{\ensuremath{-2.1}}
\expandafter\def\csname ptwoan@nemotron.sft-nc.change.code.q\endcsname{\ensuremath{q = 0.550}}
\expandafter\def\csname ptwoan@nemotron.sft-nc.change.if\endcsname{\ensuremath{-8.2}}
\expandafter\def\csname ptwoan@nemotron.sft-nc.change.if.ci\endcsname{\ensuremath{[-11.5, -4.9]}}
\expandafter\def\csname ptwoan@nemotron.sft-nc.change.if.hi\endcsname{\ensuremath{-4.9}}
\expandafter\def\csname ptwoan@nemotron.sft-nc.change.if.lo\endcsname{\ensuremath{-11.5}}
\expandafter\def\csname ptwoan@nemotron.sft-nc.change.if.q\endcsname{\ensuremath{q < 0.001}}
\expandafter\def\csname ptwoan@nemotron.sft-nc.change.math\endcsname{\ensuremath{+0.2}}
\expandafter\def\csname ptwoan@nemotron.sft-nc.change.math.ci\endcsname{\ensuremath{[-0.7, +1.1]}}
\expandafter\def\csname ptwoan@nemotron.sft-nc.change.math.hi\endcsname{\ensuremath{+1.1}}
\expandafter\def\csname ptwoan@nemotron.sft-nc.change.math.lo\endcsname{\ensuremath{-0.7}}
\expandafter\def\csname ptwoan@nemotron.sft-nc.change.math.q\endcsname{\ensuremath{q = 0.754}}
\expandafter\def\csname ptwoan@nemotron.sft-nc.change.nonmath\endcsname{\ensuremath{-0.4}}
\expandafter\def\csname ptwoan@nemotron.sft-nc.change.nonmath.ci\endcsname{\ensuremath{[-1.7, +0.8]}}
\expandafter\def\csname ptwoan@nemotron.sft-nc.change.nonmath.hi\endcsname{\ensuremath{+0.8}}
\expandafter\def\csname ptwoan@nemotron.sft-nc.change.nonmath.lo\endcsname{\ensuremath{-1.7}}
\expandafter\def\csname ptwoan@nemotron.sft-nc.change.nonmath.q\endcsname{\ensuremath{q = 0.539}}
\expandafter\def\csname ptwoan@nemotron.sft-nc.change.sci\endcsname{\ensuremath{+3.8}}
\expandafter\def\csname ptwoan@nemotron.sft-nc.change.sci.ci\endcsname{\ensuremath{[+1.1, +6.2]}}
\expandafter\def\csname ptwoan@nemotron.sft-nc.change.sci.hi\endcsname{\ensuremath{+6.2}}
\expandafter\def\csname ptwoan@nemotron.sft-nc.change.sci.lo\endcsname{\ensuremath{+1.1}}
\expandafter\def\csname ptwoan@nemotron.sft-nc.change.sci.q\endcsname{\ensuremath{q = 0.013}}
\expandafter\def\csname ptwoan@nemotron.sft-nc.cutoff.a24\endcsname{30.0}
\expandafter\def\csname ptwoan@nemotron.sft-nc.cutoff.a25\endcsname{55.6}
\expandafter\def\csname ptwoan@nemotron.sft-nc.cutoff.amc\endcsname{15.8}
\expandafter\def\csname ptwoan@nemotron.sft-nc.cutoff.gpqa\endcsname{11.6}
\expandafter\def\csname ptwoan@nemotron.sft-nc.cutoff.gsm8k\endcsname{6.4}
\expandafter\def\csname ptwoan@nemotron.sft-nc.cutoff.he\endcsname{19.1}
\expandafter\def\csname ptwoan@nemotron.sft-nc.cutoff.ife\endcsname{11.0}
\expandafter\def\csname ptwoan@nemotron.sft-nc.cutoff.jee\endcsname{12.6}
\expandafter\def\csname ptwoan@nemotron.sft-nc.cutoff.lcb\endcsname{53.2}
\expandafter\def\csname ptwoan@nemotron.sft-nc.cutoff.m500\endcsname{12.2}
\expandafter\def\csname ptwoan@nemotron.sft-nc.cutoff.mbpp\endcsname{21.4}
\expandafter\def\csname ptwoan@nemotron.sft-nc.noanswer.a24\endcsname{25.6}
\expandafter\def\csname ptwoan@nemotron.sft-nc.noanswer.a25\endcsname{50.0}
\expandafter\def\csname ptwoan@nemotron.sft-nc.noanswer.amc\endcsname{13.3}
\expandafter\def\csname ptwoan@nemotron.sft-nc.noanswer.jee\endcsname{12.8}
\expandafter\def\csname ptwoan@nemotron.sft-nc.noanswer.m500\endcsname{11.8}
\expandafter\def\csname ptwoan@nemotron.sft-nc.nocode.he\endcsname{0.0}
\expandafter\def\csname ptwoan@nemotron.sft-nc.nocode.lcb\endcsname{55.5}
\expandafter\def\csname ptwoan@nemotron.sft-nc.nocode.mbpp\endcsname{20.5}
\expandafter\def\csname ptwoan@nemotron.sft-ot3.change.avg\endcsname{\ensuremath{-1.3}}
\expandafter\def\csname ptwoan@nemotron.sft-ot3.change.avg.ci\endcsname{\ensuremath{[-2.0, -0.6]}}
\expandafter\def\csname ptwoan@nemotron.sft-ot3.change.avg.hi\endcsname{\ensuremath{-0.6}}
\expandafter\def\csname ptwoan@nemotron.sft-ot3.change.avg.lo\endcsname{\ensuremath{-2.0}}
\expandafter\def\csname ptwoan@nemotron.sft-ot3.change.avg.q\endcsname{\ensuremath{q < 0.001}}
\expandafter\def\csname ptwoan@nemotron.sft-ot3.change.code\endcsname{\ensuremath{-1.2}}
\expandafter\def\csname ptwoan@nemotron.sft-ot3.change.code.ci\endcsname{\ensuremath{[-2.2, -0.2]}}
\expandafter\def\csname ptwoan@nemotron.sft-ot3.change.code.hi\endcsname{\ensuremath{-0.2}}
\expandafter\def\csname ptwoan@nemotron.sft-ot3.change.code.lo\endcsname{\ensuremath{-2.2}}
\expandafter\def\csname ptwoan@nemotron.sft-ot3.change.code.q\endcsname{\ensuremath{q = 0.038}}
\expandafter\def\csname ptwoan@nemotron.sft-ot3.change.if\endcsname{\ensuremath{-10.0}}
\expandafter\def\csname ptwoan@nemotron.sft-ot3.change.if.ci\endcsname{\ensuremath{[-13.5, -6.5]}}
\expandafter\def\csname ptwoan@nemotron.sft-ot3.change.if.hi\endcsname{\ensuremath{-6.5}}
\expandafter\def\csname ptwoan@nemotron.sft-ot3.change.if.lo\endcsname{\ensuremath{-13.5}}
\expandafter\def\csname ptwoan@nemotron.sft-ot3.change.if.q\endcsname{\ensuremath{q < 0.001}}
\expandafter\def\csname ptwoan@nemotron.sft-ot3.change.math\endcsname{\ensuremath{-0.2}}
\expandafter\def\csname ptwoan@nemotron.sft-ot3.change.math.ci\endcsname{\ensuremath{[-0.9, +0.4]}}
\expandafter\def\csname ptwoan@nemotron.sft-ot3.change.math.hi\endcsname{\ensuremath{+0.4}}
\expandafter\def\csname ptwoan@nemotron.sft-ot3.change.math.lo\endcsname{\ensuremath{-0.9}}
\expandafter\def\csname ptwoan@nemotron.sft-ot3.change.math.q\endcsname{\ensuremath{q = 0.628}}
\expandafter\def\csname ptwoan@nemotron.sft-ot3.change.nonmath\endcsname{\ensuremath{-2.2}}
\expandafter\def\csname ptwoan@nemotron.sft-ot3.change.nonmath.ci\endcsname{\ensuremath{[-3.4, -1.1]}}
\expandafter\def\csname ptwoan@nemotron.sft-ot3.change.nonmath.hi\endcsname{\ensuremath{-1.1}}
\expandafter\def\csname ptwoan@nemotron.sft-ot3.change.nonmath.lo\endcsname{\ensuremath{-3.4}}
\expandafter\def\csname ptwoan@nemotron.sft-ot3.change.nonmath.q\endcsname{\ensuremath{q = 0.005}}
\expandafter\def\csname ptwoan@nemotron.sft-ot3.change.sci\endcsname{\ensuremath{+0.2}}
\expandafter\def\csname ptwoan@nemotron.sft-ot3.change.sci.ci\endcsname{\ensuremath{[-2.3, +2.8]}}
\expandafter\def\csname ptwoan@nemotron.sft-ot3.change.sci.hi\endcsname{\ensuremath{+2.8}}
\expandafter\def\csname ptwoan@nemotron.sft-ot3.change.sci.lo\endcsname{\ensuremath{-2.3}}
\expandafter\def\csname ptwoan@nemotron.sft-ot3.change.sci.q\endcsname{\ensuremath{q = 0.883}}
\expandafter\def\csname ptwoan@nemotron.sft-ot3.cutoff.a24\endcsname{86.7}
\expandafter\def\csname ptwoan@nemotron.sft-ot3.cutoff.a25\endcsname{100.0}
\expandafter\def\csname ptwoan@nemotron.sft-ot3.cutoff.amc\endcsname{73.3}
\expandafter\def\csname ptwoan@nemotron.sft-ot3.cutoff.gpqa\endcsname{53.2}
\expandafter\def\csname ptwoan@nemotron.sft-ot3.cutoff.gsm8k\endcsname{19.4}
\expandafter\def\csname ptwoan@nemotron.sft-ot3.cutoff.he\endcsname{87.6}
\expandafter\def\csname ptwoan@nemotron.sft-ot3.cutoff.ife\endcsname{64.9}
\expandafter\def\csname ptwoan@nemotron.sft-ot3.cutoff.jee\endcsname{62.1}
\expandafter\def\csname ptwoan@nemotron.sft-ot3.cutoff.lcb\endcsname{98.1}
\expandafter\def\csname ptwoan@nemotron.sft-ot3.cutoff.m500\endcsname{70.3}
\expandafter\def\csname ptwoan@nemotron.sft-ot3.cutoff.mbpp\endcsname{92.8}
\expandafter\def\csname ptwoan@nemotron.sft-ot3.noanswer.a24\endcsname{75.6}
\expandafter\def\csname ptwoan@nemotron.sft-ot3.noanswer.amc\endcsname{66.7}
\expandafter\def\csname ptwoan@nemotron.sft-ot3.noanswer.jee\endcsname{49.1}
\expandafter\def\csname ptwoan@nemotron.sft-ot3.noanswer.m500\endcsname{60.4}
\expandafter\def\csname ptwoan@nemotron.sft-ot3.nocode.he\endcsname{0.0}
\expandafter\def\csname ptwoan@nemotron.sft-ot3.nocode.lcb\endcsname{98.2}
\expandafter\def\csname ptwoan@nemotron.sft-ot3.nocode.mbpp\endcsname{88.7}
\expandafter\def\csname ptwoan@nemotron.sft-sr.change.code\endcsname{\ensuremath{-1.1}}
\expandafter\def\csname ptwoan@nemotron.sft-sr.change.code.ci\endcsname{\ensuremath{[-2.3, +0.2]}}
\expandafter\def\csname ptwoan@nemotron.sft-sr.change.code.hi\endcsname{\ensuremath{+0.2}}
\expandafter\def\csname ptwoan@nemotron.sft-sr.change.code.lo\endcsname{\ensuremath{-2.3}}
\expandafter\def\csname ptwoan@nemotron.sft-sr.change.code.q\endcsname{\ensuremath{q = 0.149}}
\expandafter\def\csname ptwoan@nemotron.sft-sr.change.if\endcsname{\ensuremath{-4.5}}
\expandafter\def\csname ptwoan@nemotron.sft-sr.change.if.ci\endcsname{\ensuremath{[-7.9, -1.1]}}
\expandafter\def\csname ptwoan@nemotron.sft-sr.change.if.hi\endcsname{\ensuremath{-1.1}}
\expandafter\def\csname ptwoan@nemotron.sft-sr.change.if.lo\endcsname{\ensuremath{-7.9}}
\expandafter\def\csname ptwoan@nemotron.sft-sr.change.if.q\endcsname{\ensuremath{q = 0.011}}
\expandafter\def\csname ptwoan@nemotron.sft-sr.change.math\endcsname{\ensuremath{-0.1}}
\expandafter\def\csname ptwoan@nemotron.sft-sr.change.math.ci\endcsname{\ensuremath{[-0.7, +0.6]}}
\expandafter\def\csname ptwoan@nemotron.sft-sr.change.math.hi\endcsname{\ensuremath{+0.6}}
\expandafter\def\csname ptwoan@nemotron.sft-sr.change.math.lo\endcsname{\ensuremath{-0.7}}
\expandafter\def\csname ptwoan@nemotron.sft-sr.change.math.q\endcsname{\ensuremath{q = 0.930}}
\expandafter\def\csname ptwoan@nemotron.sft-sr.change.nonmath\endcsname{\ensuremath{-1.5}}
\expandafter\def\csname ptwoan@nemotron.sft-sr.change.nonmath.ci\endcsname{\ensuremath{[-2.8, -0.2]}}
\expandafter\def\csname ptwoan@nemotron.sft-sr.change.nonmath.hi\endcsname{\ensuremath{-0.2}}
\expandafter\def\csname ptwoan@nemotron.sft-sr.change.nonmath.lo\endcsname{\ensuremath{-2.8}}
\expandafter\def\csname ptwoan@nemotron.sft-sr.change.nonmath.q\endcsname{\ensuremath{q = 0.038}}
\expandafter\def\csname ptwoan@nemotron.sft-sr.change.sci\endcsname{\ensuremath{-0.7}}
\expandafter\def\csname ptwoan@nemotron.sft-sr.change.sci.ci\endcsname{\ensuremath{[-3.2, +2.0]}}
\expandafter\def\csname ptwoan@nemotron.sft-sr.change.sci.hi\endcsname{\ensuremath{+2.0}}
\expandafter\def\csname ptwoan@nemotron.sft-sr.change.sci.lo\endcsname{\ensuremath{-3.2}}
\expandafter\def\csname ptwoan@nemotron.sft-sr.change.sci.q\endcsname{\ensuremath{q = 0.877}}
\expandafter\def\csname ptwoan@nemotron.sft-sr.cutoff.a24\endcsname{95.6}
\expandafter\def\csname ptwoan@nemotron.sft-sr.cutoff.a25\endcsname{100.0}
\expandafter\def\csname ptwoan@nemotron.sft-sr.cutoff.amc\endcsname{89.2}
\expandafter\def\csname ptwoan@nemotron.sft-sr.cutoff.gpqa\endcsname{67.5}
\expandafter\def\csname ptwoan@nemotron.sft-sr.cutoff.gsm8k\endcsname{26.3}
\expandafter\def\csname ptwoan@nemotron.sft-sr.cutoff.he\endcsname{67.3}
\expandafter\def\csname ptwoan@nemotron.sft-sr.cutoff.ife\endcsname{70.9}
\expandafter\def\csname ptwoan@nemotron.sft-sr.cutoff.jee\endcsname{72.8}
\expandafter\def\csname ptwoan@nemotron.sft-sr.cutoff.lcb\endcsname{90.5}
\expandafter\def\csname ptwoan@nemotron.sft-sr.cutoff.m500\endcsname{72.4}
\expandafter\def\csname ptwoan@nemotron.sft-sr.cutoff.mbpp\endcsname{97.1}
\expandafter\def\csname ptwoan@nemotron.sft-sr.noanswer.a24\endcsname{83.3}
\expandafter\def\csname ptwoan@nemotron.sft-sr.noanswer.amc\endcsname{74.2}
\expandafter\def\csname ptwoan@nemotron.sft-sr.noanswer.jee\endcsname{45.3}
\expandafter\def\csname ptwoan@nemotron.sft-sr.noanswer.m500\endcsname{50.4}
\expandafter\def\csname ptwoan@nemotron.sft-sr.nocode.he\endcsname{0.0}
\expandafter\def\csname ptwoan@nemotron.sft-sr.nocode.lcb\endcsname{75.6}
\expandafter\def\csname ptwoan@nemotron.sft-sr.nocode.mbpp\endcsname{46.3}
\expandafter\def\csname ptwoan@nemotron.sft.cutoff.a24\endcsname{4.4}
\expandafter\def\csname ptwoan@nemotron.sft.cutoff.a25\endcsname{12.2}
\expandafter\def\csname ptwoan@nemotron.sft.cutoff.amc\endcsname{0.8}
\expandafter\def\csname ptwoan@nemotron.sft.cutoff.gpqa\endcsname{0.0}
\expandafter\def\csname ptwoan@nemotron.sft.cutoff.gsm8k\endcsname{1.7}
\expandafter\def\csname ptwoan@nemotron.sft.cutoff.he\endcsname{1.8}
\expandafter\def\csname ptwoan@nemotron.sft.cutoff.ife\endcsname{4.7}
\expandafter\def\csname ptwoan@nemotron.sft.cutoff.jee\endcsname{1.9}
\expandafter\def\csname ptwoan@nemotron.sft.cutoff.lcb\endcsname{2.6}
\expandafter\def\csname ptwoan@nemotron.sft.cutoff.m500\endcsname{1.3}
\expandafter\def\csname ptwoan@nemotron.sft.cutoff.mbpp\endcsname{0.7}
\expandafter\def\csname ptwoan@nemotron.sft.noanswer.a24\endcsname{45.6}
\expandafter\def\csname ptwoan@nemotron.sft.noanswer.a25\endcsname{51.1}
\expandafter\def\csname ptwoan@nemotron.sft.noanswer.amc\endcsname{33.3}
\expandafter\def\csname ptwoan@nemotron.sft.noanswer.jee\endcsname{45.8}
\expandafter\def\csname ptwoan@nemotron.sft.noanswer.m500\endcsname{44.3}
\expandafter\def\csname ptwoan@nemotron.sft.nocode.he\endcsname{0.0}
\expandafter\def\csname ptwoan@nemotron.sft.nocode.lcb\endcsname{74.3}
\expandafter\def\csname ptwoan@nemotron.sft.nocode.mbpp\endcsname{8.8}
\expandafter\def\csname ptwoan@noanswer.qwen3.sft-ot3.math.max\endcsname{95.6}
\expandafter\def\csname ptwoan@noanswer.qwen3.sft-ot3.math.min\endcsname{76.2}
\expandafter\def\csname ptwoan@qwen25.sft-ot3.change.avg\endcsname{\ensuremath{-0.7}}
\expandafter\def\csname ptwoan@qwen25.sft-ot3.change.avg.ci\endcsname{\ensuremath{[-2.6, +1.3]}}
\expandafter\def\csname ptwoan@qwen25.sft-ot3.change.avg.hi\endcsname{\ensuremath{+1.3}}
\expandafter\def\csname ptwoan@qwen25.sft-ot3.change.avg.lo\endcsname{\ensuremath{-2.6}}
\expandafter\def\csname ptwoan@qwen25.sft-ot3.change.avg.q\endcsname{\ensuremath{q = 0.536}}
\expandafter\def\csname ptwoan@qwen25.sft-ot3.change.code\endcsname{\ensuremath{-17.6}}
\expandafter\def\csname ptwoan@qwen25.sft-ot3.change.code.ci\endcsname{\ensuremath{[-22.8, -12.1]}}
\expandafter\def\csname ptwoan@qwen25.sft-ot3.change.code.hi\endcsname{\ensuremath{-12.1}}
\expandafter\def\csname ptwoan@qwen25.sft-ot3.change.code.lo\endcsname{\ensuremath{-22.8}}
\expandafter\def\csname ptwoan@qwen25.sft-ot3.change.code.q\endcsname{\ensuremath{q = 0.003}}
\expandafter\def\csname ptwoan@qwen25.sft-ot3.change.if\endcsname{\ensuremath{-14.3}}
\expandafter\def\csname ptwoan@qwen25.sft-ot3.change.if.ci\endcsname{\ensuremath{[-17.8, -10.7]}}
\expandafter\def\csname ptwoan@qwen25.sft-ot3.change.if.hi\endcsname{\ensuremath{-10.7}}
\expandafter\def\csname ptwoan@qwen25.sft-ot3.change.if.lo\endcsname{\ensuremath{-17.8}}
\expandafter\def\csname ptwoan@qwen25.sft-ot3.change.if.q\endcsname{\ensuremath{q < 0.001}}
\expandafter\def\csname ptwoan@qwen25.sft-ot3.change.math\endcsname{\ensuremath{+10.4}}
\expandafter\def\csname ptwoan@qwen25.sft-ot3.change.math.ci\endcsname{\ensuremath{[+8.1, +13.0]}}
\expandafter\def\csname ptwoan@qwen25.sft-ot3.change.math.hi\endcsname{\ensuremath{+13.0}}
\expandafter\def\csname ptwoan@qwen25.sft-ot3.change.math.lo\endcsname{\ensuremath{+8.1}}
\expandafter\def\csname ptwoan@qwen25.sft-ot3.change.math.q\endcsname{\ensuremath{q = 0.001}}
\expandafter\def\csname ptwoan@qwen25.sft-ot3.change.nonmath\endcsname{\ensuremath{-9.9}}
\expandafter\def\csname ptwoan@qwen25.sft-ot3.change.nonmath.ci\endcsname{\ensuremath{[-12.8, -7.1]}}
\expandafter\def\csname ptwoan@qwen25.sft-ot3.change.nonmath.hi\endcsname{\ensuremath{-7.1}}
\expandafter\def\csname ptwoan@qwen25.sft-ot3.change.nonmath.lo\endcsname{\ensuremath{-12.8}}
\expandafter\def\csname ptwoan@qwen25.sft-ot3.change.nonmath.q\endcsname{\ensuremath{q = 0.002}}
\expandafter\def\csname ptwoan@qwen25.sft-ot3.change.sci\endcsname{\ensuremath{+3.6}}
\expandafter\def\csname ptwoan@qwen25.sft-ot3.change.sci.ci\endcsname{\ensuremath{[+1.1, +6.1]}}
\expandafter\def\csname ptwoan@qwen25.sft-ot3.change.sci.hi\endcsname{\ensuremath{+6.1}}
\expandafter\def\csname ptwoan@qwen25.sft-ot3.change.sci.lo\endcsname{\ensuremath{+1.1}}
\expandafter\def\csname ptwoan@qwen25.sft-ot3.change.sci.q\endcsname{\ensuremath{q = 0.013}}
\expandafter\def\csname ptwoan@qwen25.sft-ot3.cutoff.a24\endcsname{64.4}
\expandafter\def\csname ptwoan@qwen25.sft-ot3.cutoff.a25\endcsname{73.3}
\expandafter\def\csname ptwoan@qwen25.sft-ot3.cutoff.amc\endcsname{48.3}
\expandafter\def\csname ptwoan@qwen25.sft-ot3.cutoff.gpqa\endcsname{63.3}
\expandafter\def\csname ptwoan@qwen25.sft-ot3.cutoff.gsm8k\endcsname{8.6}
\expandafter\def\csname ptwoan@qwen25.sft-ot3.cutoff.he\endcsname{90.2}
\expandafter\def\csname ptwoan@qwen25.sft-ot3.cutoff.ife\endcsname{91.3}
\expandafter\def\csname ptwoan@qwen25.sft-ot3.cutoff.jee\endcsname{42.6}
\expandafter\def\csname ptwoan@qwen25.sft-ot3.cutoff.lcb\endcsname{93.6}
\expandafter\def\csname ptwoan@qwen25.sft-ot3.cutoff.m500\endcsname{57.1}
\expandafter\def\csname ptwoan@qwen25.sft-ot3.cutoff.mbpp\endcsname{84.0}
\expandafter\def\csname ptwoan@qwen25.sft-ot3.noanswer.a24\endcsname{42.2}
\expandafter\def\csname ptwoan@qwen25.sft-ot3.noanswer.a25\endcsname{55.6}
\expandafter\def\csname ptwoan@qwen25.sft-ot3.noanswer.amc\endcsname{20.8}
\expandafter\def\csname ptwoan@qwen25.sft-ot3.noanswer.jee\endcsname{19.3}
\expandafter\def\csname ptwoan@qwen25.sft-ot3.noanswer.m500\endcsname{21.3}
\expandafter\def\csname ptwoan@qwen25.sft-ot3.nocode.he\endcsname{3.0}
\expandafter\def\csname ptwoan@qwen25.sft-ot3.nocode.lcb\endcsname{23.6}
\expandafter\def\csname ptwoan@qwen25.sft-ot3.nocode.mbpp\endcsname{2.3}
\expandafter\def\csname ptwoan@qwen25.sft.cutoff.a24\endcsname{2.2}
\expandafter\def\csname ptwoan@qwen25.sft.cutoff.a25\endcsname{1.1}
\expandafter\def\csname ptwoan@qwen25.sft.cutoff.amc\endcsname{1.7}
\expandafter\def\csname ptwoan@qwen25.sft.cutoff.gpqa\endcsname{0.0}
\expandafter\def\csname ptwoan@qwen25.sft.cutoff.gsm8k\endcsname{0.3}
\expandafter\def\csname ptwoan@qwen25.sft.cutoff.he\endcsname{0.0}
\expandafter\def\csname ptwoan@qwen25.sft.cutoff.ife\endcsname{3.6}
\expandafter\def\csname ptwoan@qwen25.sft.cutoff.jee\endcsname{0.5}
\expandafter\def\csname ptwoan@qwen25.sft.cutoff.lcb\endcsname{0.4}
\expandafter\def\csname ptwoan@qwen25.sft.cutoff.m500\endcsname{0.2}
\expandafter\def\csname ptwoan@qwen25.sft.cutoff.mbpp\endcsname{0.1}
\expandafter\def\csname ptwoan@qwen25.sft.noanswer.jee\endcsname{27.1}
\expandafter\def\csname ptwoan@qwen25.sft.noanswer.m500\endcsname{11.8}
\expandafter\def\csname ptwoan@qwen25.sft.nocode.he\endcsname{0.0}
\expandafter\def\csname ptwoan@qwen25.sft.nocode.lcb\endcsname{0.0}
\expandafter\def\csname ptwoan@qwen25.sft.nocode.mbpp\endcsname{0.1}
\expandafter\def\csname ptwoan@qwen3.sft-ot3.change.avg\endcsname{\ensuremath{-17.2}}
\expandafter\def\csname ptwoan@qwen3.sft-ot3.change.avg.ci\endcsname{\ensuremath{[-18.7, -15.7]}}
\expandafter\def\csname ptwoan@qwen3.sft-ot3.change.avg.hi\endcsname{\ensuremath{-15.7}}
\expandafter\def\csname ptwoan@qwen3.sft-ot3.change.avg.lo\endcsname{\ensuremath{-18.7}}
\expandafter\def\csname ptwoan@qwen3.sft-ot3.change.avg.q\endcsname{\ensuremath{q < 0.001}}
\expandafter\def\csname ptwoan@qwen3.sft-ot3.change.code\endcsname{\ensuremath{-31.3}}
\expandafter\def\csname ptwoan@qwen3.sft-ot3.change.code.ci\endcsname{\ensuremath{[-35.6, -26.9]}}
\expandafter\def\csname ptwoan@qwen3.sft-ot3.change.code.hi\endcsname{\ensuremath{-26.9}}
\expandafter\def\csname ptwoan@qwen3.sft-ot3.change.code.lo\endcsname{\ensuremath{-35.6}}
\expandafter\def\csname ptwoan@qwen3.sft-ot3.change.code.q\endcsname{\ensuremath{q = 0.003}}
\expandafter\def\csname ptwoan@qwen3.sft-ot3.change.if\endcsname{\ensuremath{-20.3}}
\expandafter\def\csname ptwoan@qwen3.sft-ot3.change.if.ci\endcsname{\ensuremath{[-23.6, -17.1]}}
\expandafter\def\csname ptwoan@qwen3.sft-ot3.change.if.hi\endcsname{\ensuremath{-17.1}}
\expandafter\def\csname ptwoan@qwen3.sft-ot3.change.if.lo\endcsname{\ensuremath{-23.6}}
\expandafter\def\csname ptwoan@qwen3.sft-ot3.change.if.q\endcsname{\ensuremath{q < 0.001}}
\expandafter\def\csname ptwoan@qwen3.sft-ot3.change.math\endcsname{\ensuremath{-13.0}}
\expandafter\def\csname ptwoan@qwen3.sft-ot3.change.math.ci\endcsname{\ensuremath{[-14.5, -11.5]}}
\expandafter\def\csname ptwoan@qwen3.sft-ot3.change.math.hi\endcsname{\ensuremath{-11.5}}
\expandafter\def\csname ptwoan@qwen3.sft-ot3.change.math.lo\endcsname{\ensuremath{-14.5}}
\expandafter\def\csname ptwoan@qwen3.sft-ot3.change.math.q\endcsname{\ensuremath{q = 0.001}}
\expandafter\def\csname ptwoan@qwen3.sft-ot3.change.nonmath\endcsname{\ensuremath{-20.7}}
\expandafter\def\csname ptwoan@qwen3.sft-ot3.change.nonmath.ci\endcsname{\ensuremath{[-23.2, -18.1]}}
\expandafter\def\csname ptwoan@qwen3.sft-ot3.change.nonmath.hi\endcsname{\ensuremath{-18.1}}
\expandafter\def\csname ptwoan@qwen3.sft-ot3.change.nonmath.lo\endcsname{\ensuremath{-23.2}}
\expandafter\def\csname ptwoan@qwen3.sft-ot3.change.nonmath.q\endcsname{\ensuremath{q = 0.002}}
\expandafter\def\csname ptwoan@qwen3.sft-ot3.change.sci\endcsname{\ensuremath{-5.1}}
\expandafter\def\csname ptwoan@qwen3.sft-ot3.change.sci.ci\endcsname{\ensuremath{[-7.8, -2.3]}}
\expandafter\def\csname ptwoan@qwen3.sft-ot3.change.sci.hi\endcsname{\ensuremath{-2.3}}
\expandafter\def\csname ptwoan@qwen3.sft-ot3.change.sci.lo\endcsname{\ensuremath{-7.8}}
\expandafter\def\csname ptwoan@qwen3.sft-ot3.change.sci.q\endcsname{\ensuremath{q = 0.005}}
\expandafter\def\csname ptwoan@qwen3.sft-ot3.cutoff.a24\endcsname{0.0}
\expandafter\def\csname ptwoan@qwen3.sft-ot3.cutoff.a25\endcsname{0.0}
\expandafter\def\csname ptwoan@qwen3.sft-ot3.cutoff.amc\endcsname{0.0}
\expandafter\def\csname ptwoan@qwen3.sft-ot3.cutoff.gpqa\endcsname{0.0}
\expandafter\def\csname ptwoan@qwen3.sft-ot3.cutoff.gsm8k\endcsname{0.0}
\expandafter\def\csname ptwoan@qwen3.sft-ot3.cutoff.he\endcsname{0.0}
\expandafter\def\csname ptwoan@qwen3.sft-ot3.cutoff.ife\endcsname{0.0}
\expandafter\def\csname ptwoan@qwen3.sft-ot3.cutoff.jee\endcsname{0.0}
\expandafter\def\csname ptwoan@qwen3.sft-ot3.cutoff.lcb\endcsname{0.1}
\expandafter\def\csname ptwoan@qwen3.sft-ot3.cutoff.m500\endcsname{0.0}
\expandafter\def\csname ptwoan@qwen3.sft-ot3.cutoff.mbpp\endcsname{0.0}
\expandafter\def\csname ptwoan@qwen3.sft-ot3.noanswer.a24\endcsname{95.6}
\expandafter\def\csname ptwoan@qwen3.sft-ot3.noanswer.a25\endcsname{90.0}
\expandafter\def\csname ptwoan@qwen3.sft-ot3.noanswer.amc\endcsname{85.0}
\expandafter\def\csname ptwoan@qwen3.sft-ot3.noanswer.jee\endcsname{79.4}
\expandafter\def\csname ptwoan@qwen3.sft-ot3.noanswer.m500\endcsname{76.2}
\expandafter\def\csname ptwoan@qwen3.sft-ot3.nocode.he\endcsname{0.8}
\expandafter\def\csname ptwoan@qwen3.sft-ot3.nocode.lcb\endcsname{36.7}
\expandafter\def\csname ptwoan@qwen3.sft-ot3.nocode.mbpp\endcsname{7.1}
\expandafter\def\csname ptwoan@qwen3.sft.cutoff.a24\endcsname{1.1}
\expandafter\def\csname ptwoan@qwen3.sft.cutoff.a25\endcsname{1.1}
\expandafter\def\csname ptwoan@qwen3.sft.cutoff.amc\endcsname{0.0}
\expandafter\def\csname ptwoan@qwen3.sft.cutoff.gpqa\endcsname{0.0}
\expandafter\def\csname ptwoan@qwen3.sft.cutoff.gsm8k\endcsname{0.3}
\expandafter\def\csname ptwoan@qwen3.sft.cutoff.he\endcsname{0.2}
\expandafter\def\csname ptwoan@qwen3.sft.cutoff.ife\endcsname{3.3}
\expandafter\def\csname ptwoan@qwen3.sft.cutoff.jee\endcsname{0.3}
\expandafter\def\csname ptwoan@qwen3.sft.cutoff.lcb\endcsname{0.3}
\expandafter\def\csname ptwoan@qwen3.sft.cutoff.m500\endcsname{0.4}
\expandafter\def\csname ptwoan@qwen3.sft.cutoff.mbpp\endcsname{0.0}
\expandafter\def\csname ptwoan@qwen3.sft.noanswer.a24\endcsname{5.6}
\expandafter\def\csname ptwoan@qwen3.sft.noanswer.a25\endcsname{1.1}
\expandafter\def\csname ptwoan@qwen3.sft.noanswer.amc\endcsname{12.5}
\expandafter\def\csname ptwoan@qwen3.sft.noanswer.jee\endcsname{10.5}
\expandafter\def\csname ptwoan@qwen3.sft.noanswer.m500\endcsname{16.2}
\expandafter\def\csname ptwoan@qwen3.sft.nocode.he\endcsname{0.0}
\expandafter\def\csname ptwoan@qwen3.sft.nocode.lcb\endcsname{0.0}
\expandafter\def\csname ptwoan@qwen3.sft.nocode.mbpp\endcsname{0.0}
\expandafter\def\csname ptwoan@range.matched.sft-ot3.change.avg.max\endcsname{\ensuremath{-1.3}}
\expandafter\def\csname ptwoan@range.matched.sft-ot3.change.avg.min\endcsname{\ensuremath{-4.0}}
\expandafter\def\csname ptwoan@range.mv.from-dpo.others.code.max\endcsname{\ensuremath{+5.5}}
\expandafter\def\csname ptwoan@range.mv.from-dpo.others.code.min\endcsname{\ensuremath{-9.9}}
\expandafter\def\csname ptwoan@range.mv.from-dpo.others.if.max\endcsname{\ensuremath{-10.7}}
\expandafter\def\csname ptwoan@range.mv.from-dpo.others.if.min\endcsname{\ensuremath{-13.4}}
\expandafter\def\csname ptwoan@range.mv.from-dpo.others.math.max\endcsname{\ensuremath{+23.3}}
\expandafter\def\csname ptwoan@range.mv.from-dpo.others.math.min\endcsname{\ensuremath{+11.9}}
\expandafter\def\csname ptwoan@range.mv.from-dpo.others.nonmath.max\endcsname{\ensuremath{+3.5}}
\expandafter\def\csname ptwoan@range.mv.from-dpo.others.nonmath.min\endcsname{\ensuremath{-7.3}}
\expandafter\def\csname ptwoan@range.mv.from-dpo.others.sci.max\endcsname{\ensuremath{+7.7}}
\expandafter\def\csname ptwoan@range.mv.from-dpo.others.sci.min\endcsname{\ensuremath{-0.4}}
\expandafter\def\csname ptwoan@range.mv.from-sft.code.max\endcsname{\ensuremath{+7.4}}
\expandafter\def\csname ptwoan@range.mv.from-sft.code.min\endcsname{\ensuremath{-8.2}}
\expandafter\def\csname ptwoan@range.mv.from-sft.if.max\endcsname{\ensuremath{-9.9}}
\expandafter\def\csname ptwoan@range.mv.from-sft.if.min\endcsname{\ensuremath{-12.8}}
\expandafter\def\csname ptwoan@range.mv.from-sft.math.max\endcsname{\ensuremath{+25.4}}
\expandafter\def\csname ptwoan@range.mv.from-sft.math.min\endcsname{\ensuremath{+13.5}}
\expandafter\def\csname ptwoan@range.mv.from-sft.nonmath.max\endcsname{\ensuremath{+4.4}}
\expandafter\def\csname ptwoan@range.mv.from-sft.nonmath.min\endcsname{\ensuremath{-6.2}}
\expandafter\def\csname ptwoan@range.mv.from-sft.sci.max\endcsname{\ensuremath{+6.9}}
\expandafter\def\csname ptwoan@range.mv.from-sft.sci.min\endcsname{\ensuremath{+0.1}}
\expandafter\def\csname ptwoan@smollm.sft-ar.change.code\endcsname{\ensuremath{-2.1}}
\expandafter\def\csname ptwoan@smollm.sft-ar.change.code.ci\endcsname{\ensuremath{[-6.9, +2.8]}}
\expandafter\def\csname ptwoan@smollm.sft-ar.change.code.hi\endcsname{\ensuremath{+2.8}}
\expandafter\def\csname ptwoan@smollm.sft-ar.change.code.lo\endcsname{\ensuremath{-6.9}}
\expandafter\def\csname ptwoan@smollm.sft-ar.change.code.q\endcsname{\ensuremath{q = 0.550}}
\expandafter\def\csname ptwoan@smollm.sft-ar.change.if\endcsname{\ensuremath{-7.2}}
\expandafter\def\csname ptwoan@smollm.sft-ar.change.if.ci\endcsname{\ensuremath{[-9.7, -4.6]}}
\expandafter\def\csname ptwoan@smollm.sft-ar.change.if.hi\endcsname{\ensuremath{-4.6}}
\expandafter\def\csname ptwoan@smollm.sft-ar.change.if.lo\endcsname{\ensuremath{-9.7}}
\expandafter\def\csname ptwoan@smollm.sft-ar.change.if.q\endcsname{\ensuremath{q < 0.001}}
\expandafter\def\csname ptwoan@smollm.sft-ar.change.nonmath\endcsname{\ensuremath{-1.9}}
\expandafter\def\csname ptwoan@smollm.sft-ar.change.nonmath.ci\endcsname{\ensuremath{[-4.6, +0.8]}}
\expandafter\def\csname ptwoan@smollm.sft-ar.change.nonmath.hi\endcsname{\ensuremath{+0.8}}
\expandafter\def\csname ptwoan@smollm.sft-ar.change.nonmath.lo\endcsname{\ensuremath{-4.6}}
\expandafter\def\csname ptwoan@smollm.sft-ar.change.nonmath.q\endcsname{\ensuremath{q = 0.196}}
\expandafter\def\csname ptwoan@smollm.sft-ar.change.sci\endcsname{\ensuremath{+1.1}}
\expandafter\def\csname ptwoan@smollm.sft-ar.change.sci.ci\endcsname{\ensuremath{[-1.0, +3.3]}}
\expandafter\def\csname ptwoan@smollm.sft-ar.change.sci.hi\endcsname{\ensuremath{+3.3}}
\expandafter\def\csname ptwoan@smollm.sft-ar.change.sci.lo\endcsname{\ensuremath{-1.0}}
\expandafter\def\csname ptwoan@smollm.sft-ar.change.sci.q\endcsname{\ensuremath{q = 0.555}}
\expandafter\def\csname ptwoan@smollm.sft-ar.cutoff.gpqa\endcsname{0.0}
\expandafter\def\csname ptwoan@smollm.sft-ar.cutoff.gsm8k\endcsname{4.4}
\expandafter\def\csname ptwoan@smollm.sft-ar.cutoff.he\endcsname{43.9}
\expandafter\def\csname ptwoan@smollm.sft-ar.cutoff.ife\endcsname{23.0}
\expandafter\def\csname ptwoan@smollm.sft-ar.cutoff.jee\endcsname{0.0}
\expandafter\def\csname ptwoan@smollm.sft-ar.cutoff.lcb\endcsname{49.1}
\expandafter\def\csname ptwoan@smollm.sft-ar.cutoff.m500\endcsname{0.0}
\expandafter\def\csname ptwoan@smollm.sft-ar.cutoff.mbpp\endcsname{43.1}
\expandafter\def\csname ptwoan@smollm.sft-ar.noanswer.jee\endcsname{25.3}
\expandafter\def\csname ptwoan@smollm.sft-ar.noanswer.m500\endcsname{25.5}
\expandafter\def\csname ptwoan@smollm.sft-ar.nocode.he\endcsname{2.8}
\expandafter\def\csname ptwoan@smollm.sft-ar.nocode.lcb\endcsname{5.1}
\expandafter\def\csname ptwoan@smollm.sft-ar.nocode.mbpp\endcsname{2.1}
\expandafter\def\csname ptwoan@smollm.sft-nc.change.code\endcsname{\ensuremath{+1.9}}
\expandafter\def\csname ptwoan@smollm.sft-nc.change.code.ci\endcsname{\ensuremath{[-3.2, +6.8]}}
\expandafter\def\csname ptwoan@smollm.sft-nc.change.code.hi\endcsname{\ensuremath{+6.8}}
\expandafter\def\csname ptwoan@smollm.sft-nc.change.code.lo\endcsname{\ensuremath{-3.2}}
\expandafter\def\csname ptwoan@smollm.sft-nc.change.code.q\endcsname{\ensuremath{q = 0.558}}
\expandafter\def\csname ptwoan@smollm.sft-nc.change.if\endcsname{\ensuremath{-11.4}}
\expandafter\def\csname ptwoan@smollm.sft-nc.change.if.ci\endcsname{\ensuremath{[-14.7, -8.3]}}
\expandafter\def\csname ptwoan@smollm.sft-nc.change.if.hi\endcsname{\ensuremath{-8.3}}
\expandafter\def\csname ptwoan@smollm.sft-nc.change.if.lo\endcsname{\ensuremath{-14.7}}
\expandafter\def\csname ptwoan@smollm.sft-nc.change.if.q\endcsname{\ensuremath{q < 0.001}}
\expandafter\def\csname ptwoan@smollm.sft-nc.change.math\endcsname{\ensuremath{+3.5}}
\expandafter\def\csname ptwoan@smollm.sft-nc.change.math.ci\endcsname{\ensuremath{[+2.4, +4.5]}}
\expandafter\def\csname ptwoan@smollm.sft-nc.change.math.hi\endcsname{\ensuremath{+4.5}}
\expandafter\def\csname ptwoan@smollm.sft-nc.change.math.lo\endcsname{\ensuremath{+2.4}}
\expandafter\def\csname ptwoan@smollm.sft-nc.change.math.q\endcsname{\ensuremath{q = 0.001}}
\expandafter\def\csname ptwoan@smollm.sft-nc.change.nonmath\endcsname{\ensuremath{-1.1}}
\expandafter\def\csname ptwoan@smollm.sft-nc.change.nonmath.ci\endcsname{\ensuremath{[-3.9, +1.7]}}
\expandafter\def\csname ptwoan@smollm.sft-nc.change.nonmath.hi\endcsname{\ensuremath{+1.7}}
\expandafter\def\csname ptwoan@smollm.sft-nc.change.nonmath.lo\endcsname{\ensuremath{-3.9}}
\expandafter\def\csname ptwoan@smollm.sft-nc.change.nonmath.q\endcsname{\ensuremath{q = 0.524}}
\expandafter\def\csname ptwoan@smollm.sft-nc.change.sci\endcsname{\ensuremath{-0.4}}
\expandafter\def\csname ptwoan@smollm.sft-nc.change.sci.ci\endcsname{\ensuremath{[-3.6, +2.5]}}
\expandafter\def\csname ptwoan@smollm.sft-nc.change.sci.hi\endcsname{\ensuremath{+2.5}}
\expandafter\def\csname ptwoan@smollm.sft-nc.change.sci.lo\endcsname{\ensuremath{-3.6}}
\expandafter\def\csname ptwoan@smollm.sft-nc.change.sci.q\endcsname{\ensuremath{q = 0.877}}
\expandafter\def\csname ptwoan@smollm.sft-nc.cutoff.a24\endcsname{0.0}
\expandafter\def\csname ptwoan@smollm.sft-nc.cutoff.a25\endcsname{0.0}
\expandafter\def\csname ptwoan@smollm.sft-nc.cutoff.amc\endcsname{0.0}
\expandafter\def\csname ptwoan@smollm.sft-nc.cutoff.gpqa\endcsname{0.0}
\expandafter\def\csname ptwoan@smollm.sft-nc.cutoff.gsm8k\endcsname{4.6}
\expandafter\def\csname ptwoan@smollm.sft-nc.cutoff.he\endcsname{98.0}
\expandafter\def\csname ptwoan@smollm.sft-nc.cutoff.ife\endcsname{91.2}
\expandafter\def\csname ptwoan@smollm.sft-nc.cutoff.jee\endcsname{0.0}
\expandafter\def\csname ptwoan@smollm.sft-nc.cutoff.lcb\endcsname{96.0}
\expandafter\def\csname ptwoan@smollm.sft-nc.cutoff.m500\endcsname{0.0}
\expandafter\def\csname ptwoan@smollm.sft-nc.cutoff.mbpp\endcsname{97.7}
\expandafter\def\csname ptwoan@smollm.sft-nc.noanswer.a24\endcsname{35.6}
\expandafter\def\csname ptwoan@smollm.sft-nc.noanswer.a25\endcsname{47.8}
\expandafter\def\csname ptwoan@smollm.sft-nc.noanswer.amc\endcsname{39.2}
\expandafter\def\csname ptwoan@smollm.sft-nc.noanswer.jee\endcsname{31.9}
\expandafter\def\csname ptwoan@smollm.sft-nc.noanswer.m500\endcsname{28.4}
\expandafter\def\csname ptwoan@smollm.sft-nc.nocode.he\endcsname{1.0}
\expandafter\def\csname ptwoan@smollm.sft-nc.nocode.lcb\endcsname{1.8}
\expandafter\def\csname ptwoan@smollm.sft-nc.nocode.mbpp\endcsname{1.9}
\expandafter\def\csname ptwoan@smollm.sft-ot3.change.avg\endcsname{\ensuremath{-3.8}}
\expandafter\def\csname ptwoan@smollm.sft-ot3.change.avg.ci\endcsname{\ensuremath{[-5.1, -2.4]}}
\expandafter\def\csname ptwoan@smollm.sft-ot3.change.avg.hi\endcsname{\ensuremath{-2.4}}
\expandafter\def\csname ptwoan@smollm.sft-ot3.change.avg.lo\endcsname{\ensuremath{-5.1}}
\expandafter\def\csname ptwoan@smollm.sft-ot3.change.avg.q\endcsname{\ensuremath{q < 0.001}}
\expandafter\def\csname ptwoan@smollm.sft-ot3.change.code\endcsname{\ensuremath{-7.6}}
\expandafter\def\csname ptwoan@smollm.sft-ot3.change.code.ci\endcsname{\ensuremath{[-12.1, -3.0]}}
\expandafter\def\csname ptwoan@smollm.sft-ot3.change.code.hi\endcsname{\ensuremath{-3.0}}
\expandafter\def\csname ptwoan@smollm.sft-ot3.change.code.lo\endcsname{\ensuremath{-12.1}}
\expandafter\def\csname ptwoan@smollm.sft-ot3.change.code.q\endcsname{\ensuremath{q = 0.007}}
\expandafter\def\csname ptwoan@smollm.sft-ot3.change.if\endcsname{\ensuremath{-12.2}}
\expandafter\def\csname ptwoan@smollm.sft-ot3.change.if.ci\endcsname{\ensuremath{[-14.9, -9.6]}}
\expandafter\def\csname ptwoan@smollm.sft-ot3.change.if.hi\endcsname{\ensuremath{-9.6}}
\expandafter\def\csname ptwoan@smollm.sft-ot3.change.if.lo\endcsname{\ensuremath{-14.9}}
\expandafter\def\csname ptwoan@smollm.sft-ot3.change.if.q\endcsname{\ensuremath{q < 0.001}}
\expandafter\def\csname ptwoan@smollm.sft-ot3.change.math\endcsname{\ensuremath{-0.6}}
\expandafter\def\csname ptwoan@smollm.sft-ot3.change.math.ci\endcsname{\ensuremath{[-1.3, +0.1]}}
\expandafter\def\csname ptwoan@smollm.sft-ot3.change.math.hi\endcsname{\ensuremath{+0.1}}
\expandafter\def\csname ptwoan@smollm.sft-ot3.change.math.lo\endcsname{\ensuremath{-1.3}}
\expandafter\def\csname ptwoan@smollm.sft-ot3.change.math.q\endcsname{\ensuremath{q = 0.150}}
\expandafter\def\csname ptwoan@smollm.sft-ot3.change.nonmath\endcsname{\ensuremath{-6.4}}
\expandafter\def\csname ptwoan@smollm.sft-ot3.change.nonmath.ci\endcsname{\ensuremath{[-8.8, -4.0]}}
\expandafter\def\csname ptwoan@smollm.sft-ot3.change.nonmath.hi\endcsname{\ensuremath{-4.0}}
\expandafter\def\csname ptwoan@smollm.sft-ot3.change.nonmath.lo\endcsname{\ensuremath{-8.8}}
\expandafter\def\csname ptwoan@smollm.sft-ot3.change.nonmath.q\endcsname{\ensuremath{q = 0.002}}
\expandafter\def\csname ptwoan@smollm.sft-ot3.change.sci\endcsname{\ensuremath{-1.7}}
\expandafter\def\csname ptwoan@smollm.sft-ot3.change.sci.ci\endcsname{\ensuremath{[-3.3, +0.0]}}
\expandafter\def\csname ptwoan@smollm.sft-ot3.change.sci.hi\endcsname{\ensuremath{+0.0}}
\expandafter\def\csname ptwoan@smollm.sft-ot3.change.sci.lo\endcsname{\ensuremath{-3.3}}
\expandafter\def\csname ptwoan@smollm.sft-ot3.change.sci.q\endcsname{\ensuremath{q = 0.122}}
\expandafter\def\csname ptwoan@smollm.sft-ot3.cutoff.a24\endcsname{77.8}
\expandafter\def\csname ptwoan@smollm.sft-ot3.cutoff.a25\endcsname{91.1}
\expandafter\def\csname ptwoan@smollm.sft-ot3.cutoff.amc\endcsname{72.5}
\expandafter\def\csname ptwoan@smollm.sft-ot3.cutoff.gpqa\endcsname{3.4}
\expandafter\def\csname ptwoan@smollm.sft-ot3.cutoff.gsm8k\endcsname{25.2}
\expandafter\def\csname ptwoan@smollm.sft-ot3.cutoff.he\endcsname{27.8}
\expandafter\def\csname ptwoan@smollm.sft-ot3.cutoff.ife\endcsname{6.9}
\expandafter\def\csname ptwoan@smollm.sft-ot3.cutoff.jee\endcsname{74.2}
\expandafter\def\csname ptwoan@smollm.sft-ot3.cutoff.lcb\endcsname{61.7}
\expandafter\def\csname ptwoan@smollm.sft-ot3.cutoff.m500\endcsname{61.1}
\expandafter\def\csname ptwoan@smollm.sft-ot3.cutoff.mbpp\endcsname{47.5}
\expandafter\def\csname ptwoan@smollm.sft-ot3.noanswer.a24\endcsname{81.1}
\expandafter\def\csname ptwoan@smollm.sft-ot3.noanswer.a25\endcsname{94.4}
\expandafter\def\csname ptwoan@smollm.sft-ot3.noanswer.amc\endcsname{65.8}
\expandafter\def\csname ptwoan@smollm.sft-ot3.noanswer.jee\endcsname{59.8}
\expandafter\def\csname ptwoan@smollm.sft-ot3.noanswer.m500\endcsname{54.1}
\expandafter\def\csname ptwoan@smollm.sft-ot3.nocode.he\endcsname{0.8}
\expandafter\def\csname ptwoan@smollm.sft-ot3.nocode.lcb\endcsname{6.4}
\expandafter\def\csname ptwoan@smollm.sft-ot3.nocode.mbpp\endcsname{3.4}
\expandafter\def\csname ptwoan@smollm.sft-sr.change.code\endcsname{\ensuremath{-8.7}}
\expandafter\def\csname ptwoan@smollm.sft-sr.change.code.ci\endcsname{\ensuremath{[-13.0, -4.2]}}
\expandafter\def\csname ptwoan@smollm.sft-sr.change.code.hi\endcsname{\ensuremath{-4.2}}
\expandafter\def\csname ptwoan@smollm.sft-sr.change.code.lo\endcsname{\ensuremath{-13.0}}
\expandafter\def\csname ptwoan@smollm.sft-sr.change.code.q\endcsname{\ensuremath{q = 0.003}}
\expandafter\def\csname ptwoan@smollm.sft-sr.change.if\endcsname{\ensuremath{-12.5}}
\expandafter\def\csname ptwoan@smollm.sft-sr.change.if.ci\endcsname{\ensuremath{[-15.8, -9.4]}}
\expandafter\def\csname ptwoan@smollm.sft-sr.change.if.hi\endcsname{\ensuremath{-9.4}}
\expandafter\def\csname ptwoan@smollm.sft-sr.change.if.lo\endcsname{\ensuremath{-15.8}}
\expandafter\def\csname ptwoan@smollm.sft-sr.change.if.q\endcsname{\ensuremath{q < 0.001}}
\expandafter\def\csname ptwoan@smollm.sft-sr.change.math\endcsname{\ensuremath{+3.1}}
\expandafter\def\csname ptwoan@smollm.sft-sr.change.math.ci\endcsname{\ensuremath{[+2.2, +3.9]}}
\expandafter\def\csname ptwoan@smollm.sft-sr.change.math.hi\endcsname{\ensuremath{+3.9}}
\expandafter\def\csname ptwoan@smollm.sft-sr.change.math.lo\endcsname{\ensuremath{+2.2}}
\expandafter\def\csname ptwoan@smollm.sft-sr.change.math.q\endcsname{\ensuremath{q = 0.001}}
\expandafter\def\csname ptwoan@smollm.sft-sr.change.nonmath\endcsname{\ensuremath{-6.5}}
\expandafter\def\csname ptwoan@smollm.sft-sr.change.nonmath.ci\endcsname{\ensuremath{[-9.0, -4.1]}}
\expandafter\def\csname ptwoan@smollm.sft-sr.change.nonmath.hi\endcsname{\ensuremath{-4.1}}
\expandafter\def\csname ptwoan@smollm.sft-sr.change.nonmath.lo\endcsname{\ensuremath{-9.0}}
\expandafter\def\csname ptwoan@smollm.sft-sr.change.nonmath.q\endcsname{\ensuremath{q = 0.002}}
\expandafter\def\csname ptwoan@smollm.sft-sr.change.sci\endcsname{\ensuremath{-0.3}}
\expandafter\def\csname ptwoan@smollm.sft-sr.change.sci.ci\endcsname{\ensuremath{[-2.3, +1.7]}}
\expandafter\def\csname ptwoan@smollm.sft-sr.change.sci.hi\endcsname{\ensuremath{+1.7}}
\expandafter\def\csname ptwoan@smollm.sft-sr.change.sci.lo\endcsname{\ensuremath{-2.3}}
\expandafter\def\csname ptwoan@smollm.sft-sr.change.sci.q\endcsname{\ensuremath{q = 0.877}}
\expandafter\def\csname ptwoan@smollm.sft-sr.cutoff.a24\endcsname{0.0}
\expandafter\def\csname ptwoan@smollm.sft-sr.cutoff.a25\endcsname{0.0}
\expandafter\def\csname ptwoan@smollm.sft-sr.cutoff.amc\endcsname{0.0}
\expandafter\def\csname ptwoan@smollm.sft-sr.cutoff.gpqa\endcsname{0.0}
\expandafter\def\csname ptwoan@smollm.sft-sr.cutoff.gsm8k\endcsname{3.1}
\expandafter\def\csname ptwoan@smollm.sft-sr.cutoff.he\endcsname{38.2}
\expandafter\def\csname ptwoan@smollm.sft-sr.cutoff.ife\endcsname{31.9}
\expandafter\def\csname ptwoan@smollm.sft-sr.cutoff.jee\endcsname{0.0}
\expandafter\def\csname ptwoan@smollm.sft-sr.cutoff.lcb\endcsname{78.2}
\expandafter\def\csname ptwoan@smollm.sft-sr.cutoff.m500\endcsname{0.0}
\expandafter\def\csname ptwoan@smollm.sft-sr.cutoff.mbpp\endcsname{50.5}
\expandafter\def\csname ptwoan@smollm.sft-sr.noanswer.a24\endcsname{68.9}
\expandafter\def\csname ptwoan@smollm.sft-sr.noanswer.a25\endcsname{85.6}
\expandafter\def\csname ptwoan@smollm.sft-sr.noanswer.amc\endcsname{43.3}
\expandafter\def\csname ptwoan@smollm.sft-sr.noanswer.jee\endcsname{41.5}
\expandafter\def\csname ptwoan@smollm.sft-sr.noanswer.m500\endcsname{32.0}
\expandafter\def\csname ptwoan@smollm.sft-sr.nocode.he\endcsname{4.3}
\expandafter\def\csname ptwoan@smollm.sft-sr.nocode.lcb\endcsname{35.6}
\expandafter\def\csname ptwoan@smollm.sft-sr.nocode.mbpp\endcsname{2.5}
\expandafter\def\csname ptwoan@smollm.sft.cutoff.a24\endcsname{1.1}
\expandafter\def\csname ptwoan@smollm.sft.cutoff.a25\endcsname{7.8}
\expandafter\def\csname ptwoan@smollm.sft.cutoff.amc\endcsname{0.0}
\expandafter\def\csname ptwoan@smollm.sft.cutoff.gpqa\endcsname{0.0}
\expandafter\def\csname ptwoan@smollm.sft.cutoff.gsm8k\endcsname{3.8}
\expandafter\def\csname ptwoan@smollm.sft.cutoff.he\endcsname{0.6}
\expandafter\def\csname ptwoan@smollm.sft.cutoff.ife\endcsname{3.5}
\expandafter\def\csname ptwoan@smollm.sft.cutoff.jee\endcsname{1.5}
\expandafter\def\csname ptwoan@smollm.sft.cutoff.lcb\endcsname{0.5}
\expandafter\def\csname ptwoan@smollm.sft.cutoff.m500\endcsname{0.8}
\expandafter\def\csname ptwoan@smollm.sft.cutoff.mbpp\endcsname{0.3}
\expandafter\def\csname ptwoan@smollm.sft.noanswer.a24\endcsname{31.1}
\expandafter\def\csname ptwoan@smollm.sft.noanswer.a25\endcsname{23.3}
\expandafter\def\csname ptwoan@smollm.sft.noanswer.amc\endcsname{22.5}
\expandafter\def\csname ptwoan@smollm.sft.noanswer.jee\endcsname{10.6}
\expandafter\def\csname ptwoan@smollm.sft.noanswer.m500\endcsname{22.8}
\expandafter\def\csname ptwoan@smollm.sft.nocode.he\endcsname{0.2}
\expandafter\def\csname ptwoan@smollm.sft.nocode.lcb\endcsname{0.0}
\expandafter\def\csname ptwoan@smollm.sft.nocode.mbpp\endcsname{0.0}
\expandafter\def\csname ptwoan@exclusion.rerun.with-ot3.m500\endcsname{\ensuremath{+32.7}}
\expandafter\def\csname ptwoan@exclusion.rerun.with-ot3.m500.ci\endcsname{\ensuremath{[+29.3, +35.8]}}
\expandafter\def\csname ptwoan@exclusion.rerun.with-ot3.m500.lo\endcsname{\ensuremath{+29.3}}
\expandafter\def\csname ptwoan@exclusion.rerun.with-ot3.m500.hi\endcsname{\ensuremath{+35.8}}
\expandafter\def\csname ptwoan@exclusion.rerun.with-ot3.m500.q\endcsname{\ensuremath{q < 0.001}}
\expandafter\def\csname ptwoan@exclusion.rerun.without-ot3.m500\endcsname{\ensuremath{+8.6}}
\expandafter\def\csname ptwoan@exclusion.rerun.without-ot3.m500.ci\endcsname{\ensuremath{[+6.1, +10.9]}}
\expandafter\def\csname ptwoan@exclusion.rerun.without-ot3.m500.lo\endcsname{\ensuremath{+6.1}}
\expandafter\def\csname ptwoan@exclusion.rerun.without-ot3.m500.hi\endcsname{\ensuremath{+10.9}}
\expandafter\def\csname ptwoan@exclusion.rerun.without-ot3.m500.q\endcsname{\ensuremath{q < 0.001}}
\expandafter\def\csname ptwoan@exclusion.rerun.difference.m500\endcsname{\ensuremath{+24.1}}
\expandafter\def\csname ptwoan@exclusion.rerun.difference.m500.ci\endcsname{\ensuremath{[+20.3, +28.0]}}
\expandafter\def\csname ptwoan@exclusion.rerun.difference.m500.lo\endcsname{\ensuremath{+20.3}}
\expandafter\def\csname ptwoan@exclusion.rerun.difference.m500.hi\endcsname{\ensuremath{+28.0}}
\expandafter\def\csname ptwoan@exclusion.rerun.difference.m500.q\endcsname{\ensuremath{q < 0.001}}
\expandafter\def\csname ptwoan@rerun.mv.ot3.m500\endcsname{70.1}
\expandafter\def\csname ptwoan@rerun.mv.ot3.m500.min\endcsname{68.6}
\expandafter\def\csname ptwoan@rerun.mv.ot3.m500.max\endcsname{71.0}
\expandafter\def\csname ptwoan@rerun.mv.ot3.m500.released.run1\endcsname{69.4}
\expandafter\def\csname ptwoan@rerun.mv.ot3.m500.released.run2\endcsname{71.2}
\expandafter\def\csname ptwoan@rerun.mv.ot3.m500.released.run3\endcsname{68.8}
\expandafter\def\csname ptwoan@rerun.mv.base.m500\endcsname{37.5}
\expandafter\def\csname ptwoan@rerun.mv.base.m500.min\endcsname{36.0}
\expandafter\def\csname ptwoan@rerun.mv.base.m500.max\endcsname{39.2}
\expandafter\def\csname ptwoan@rerun.mv.base.m500.released.run1\endcsname{33.6}
\expandafter\def\csname ptwoan@rerun.mv.base.m500.released.run2\endcsname{51.6}
\expandafter\def\csname ptwoan@rerun.mv.base.m500.released.run3\endcsname{54.4}
\expandafter\def\csname ptwoan@rerun.mvnoot3.ot3.m500\endcsname{37.9}
\expandafter\def\csname ptwoan@rerun.mvnoot3.ot3.m500.min\endcsname{36.4}
\expandafter\def\csname ptwoan@rerun.mvnoot3.ot3.m500.max\endcsname{39.2}
\expandafter\def\csname ptwoan@rerun.mvnoot3.ot3.m500.released.run1\endcsname{38.0}
\expandafter\def\csname ptwoan@rerun.mvnoot3.ot3.m500.released.run2\endcsname{37.8}
\expandafter\def\csname ptwoan@rerun.mvnoot3.ot3.m500.released.run3\endcsname{39.8}
\expandafter\def\csname ptwoan@rerun.mvnoot3.base.m500\endcsname{29.3}
\expandafter\def\csname ptwoan@rerun.mvnoot3.base.m500.min\endcsname{26.2}
\expandafter\def\csname ptwoan@rerun.mvnoot3.base.m500.max\endcsname{32.0}
\expandafter\def\csname ptwoan@rerun.mvnoot3.base.m500.released.run1\endcsname{34.6}
\expandafter\def\csname ptwoan@rerun.mvnoot3.base.m500.released.run2\endcsname{28.6}
\expandafter\def\csname ptwoan@rerun.mvnoot3.base.m500.released.run3\endcsname{26.2}
\expandafter\def\csname ptwoan@rerun.others.maxdiff\endcsname{0.7}
\expandafter\def\csname ptwoan@rerun.cells.n\endcsname{100}
\expandafter\def\csname ptwoan@rerun.cells.within\endcsname{94}
\expandafter\def\csname ptwoan@rerun.cells.median\endcsname{\ensuremath{-0.3}}
\expandafter\def\csname ptwoan@comma-mvr.sft-ot3.change.avg\endcsname{\ensuremath{+15.8}}
\expandafter\def\csname ptwoan@comma-mvr.sft-ot3.change.avg.ci\endcsname{\ensuremath{[+13.2, +18.4]}}
\expandafter\def\csname ptwoan@comma-mvr.sft-ot3.change.avg.lo\endcsname{\ensuremath{+13.2}}
\expandafter\def\csname ptwoan@comma-mvr.sft-ot3.change.avg.hi\endcsname{\ensuremath{+18.4}}
\expandafter\def\csname ptwoan@comma-mvr.sft-ot3.change.avg.q\endcsname{\ensuremath{q < 0.001}}
\expandafter\def\csname ptwoan@nemotron-mvr.sft-ot3.change.avg\endcsname{\ensuremath{+14.2}}
\expandafter\def\csname ptwoan@nemotron-mvr.sft-ot3.change.avg.ci\endcsname{\ensuremath{[+11.6, +16.7]}}
\expandafter\def\csname ptwoan@nemotron-mvr.sft-ot3.change.avg.lo\endcsname{\ensuremath{+11.6}}
\expandafter\def\csname ptwoan@nemotron-mvr.sft-ot3.change.avg.hi\endcsname{\ensuremath{+16.7}}
\expandafter\def\csname ptwoan@nemotron-mvr.sft-ot3.change.avg.q\endcsname{\ensuremath{q < 0.001}}
\expandafter\def\csname ptwoan@fineweb-mvr.sft-ot3.change.avg\endcsname{\ensuremath{+13.3}}
\expandafter\def\csname ptwoan@fineweb-mvr.sft-ot3.change.avg.ci\endcsname{\ensuremath{[+10.7, +16.0]}}
\expandafter\def\csname ptwoan@fineweb-mvr.sft-ot3.change.avg.lo\endcsname{\ensuremath{+10.7}}
\expandafter\def\csname ptwoan@fineweb-mvr.sft-ot3.change.avg.hi\endcsname{\ensuremath{+16.0}}
\expandafter\def\csname ptwoan@fineweb-mvr.sft-ot3.change.avg.q\endcsname{\ensuremath{q < 0.001}}
\expandafter\def\csname ptwoan@enrichment.comma.difference.avg\endcsname{\ensuremath{+19.8}}
\expandafter\def\csname ptwoan@enrichment.comma.difference.avg.ci\endcsname{\ensuremath{[+16.5, +23.0]}}
\expandafter\def\csname ptwoan@enrichment.comma.difference.avg.lo\endcsname{\ensuremath{+16.5}}
\expandafter\def\csname ptwoan@enrichment.comma.difference.avg.hi\endcsname{\ensuremath{+23.0}}
\expandafter\def\csname ptwoan@enrichment.comma.difference.avg.q\endcsname{\ensuremath{q < 0.001}}
\expandafter\def\csname ptwoan@enrichment.comma.difference.m500\endcsname{\ensuremath{+52.8}}
\expandafter\def\csname ptwoan@enrichment.comma.difference.m500.ci\endcsname{\ensuremath{[+49.3, +56.5]}}
\expandafter\def\csname ptwoan@enrichment.comma.difference.m500.lo\endcsname{\ensuremath{+49.3}}
\expandafter\def\csname ptwoan@enrichment.comma.difference.m500.hi\endcsname{\ensuremath{+56.5}}
\expandafter\def\csname ptwoan@enrichment.comma.difference.m500.q\endcsname{\ensuremath{q < 0.001}}
\expandafter\def\csname ptwoan@enrichment.nemotron.difference.avg\endcsname{\ensuremath{+15.5}}
\expandafter\def\csname ptwoan@enrichment.nemotron.difference.avg.ci\endcsname{\ensuremath{[+12.8, +18.3]}}
\expandafter\def\csname ptwoan@enrichment.nemotron.difference.avg.lo\endcsname{\ensuremath{+12.8}}
\expandafter\def\csname ptwoan@enrichment.nemotron.difference.avg.hi\endcsname{\ensuremath{+18.3}}
\expandafter\def\csname ptwoan@enrichment.nemotron.difference.avg.q\endcsname{\ensuremath{q < 0.001}}
\expandafter\def\csname ptwoan@enrichment.nemotron.difference.m500\endcsname{\ensuremath{+52.9}}
\expandafter\def\csname ptwoan@enrichment.nemotron.difference.m500.ci\endcsname{\ensuremath{[+49.3, +56.4]}}
\expandafter\def\csname ptwoan@enrichment.nemotron.difference.m500.lo\endcsname{\ensuremath{+49.3}}
\expandafter\def\csname ptwoan@enrichment.nemotron.difference.m500.hi\endcsname{\ensuremath{+56.4}}
\expandafter\def\csname ptwoan@enrichment.nemotron.difference.m500.q\endcsname{\ensuremath{q < 0.001}}
\expandafter\def\csname ptwoan@enrichment.fineweb.difference.avg\endcsname{\ensuremath{+14.6}}
\expandafter\def\csname ptwoan@enrichment.fineweb.difference.avg.ci\endcsname{\ensuremath{[+11.8, +17.5]}}
\expandafter\def\csname ptwoan@enrichment.fineweb.difference.avg.lo\endcsname{\ensuremath{+11.8}}
\expandafter\def\csname ptwoan@enrichment.fineweb.difference.avg.hi\endcsname{\ensuremath{+17.5}}
\expandafter\def\csname ptwoan@enrichment.fineweb.difference.avg.q\endcsname{\ensuremath{q < 0.001}}
\expandafter\def\csname ptwoan@enrichment.fineweb.difference.m500\endcsname{\ensuremath{+52.3}}
\expandafter\def\csname ptwoan@enrichment.fineweb.difference.m500.ci\endcsname{\ensuremath{[+48.8, +55.7]}}
\expandafter\def\csname ptwoan@enrichment.fineweb.difference.m500.lo\endcsname{\ensuremath{+48.8}}
\expandafter\def\csname ptwoan@enrichment.fineweb.difference.m500.hi\endcsname{\ensuremath{+55.7}}
\expandafter\def\csname ptwoan@enrichment.fineweb.difference.m500.q\endcsname{\ensuremath{q < 0.001}}
\expandafter\def\csname ptwoan@range.enriched.sft-ot3.change.avg.min\endcsname{\ensuremath{+13.3}}
\expandafter\def\csname ptwoan@range.enriched.sft-ot3.change.avg.max\endcsname{\ensuremath{+15.8}}
\expandafter\def\csname ptwoan@count.enrichment-family\endcsname{nine}
\expandafter\def\csname ptwoan@enrichment.difference.qmax\endcsname{\ensuremath{q < 0.001}}
\expandafter\def\csname ptwoan@enrichment.difference.avg.min\endcsname{\ensuremath{+14.6}}
\expandafter\def\csname ptwoan@enrichment.difference.avg.max\endcsname{\ensuremath{+19.8}}
\expandafter\def\csname ptwoan@enrichment.difference.m500.min\endcsname{\ensuremath{+52.3}}
\expandafter\def\csname ptwoan@enrichment.difference.m500.max\endcsname{\ensuremath{+52.9}}

\providecommand{\langci}[1]{\ifcsname langci@#1\endcsname\csname langci@#1\endcsname\else\textbf{??#1??}\fi}
\expandafter\def\csname langci@comma.base.arc-c\endcsname{39.7}
\expandafter\def\csname langci@comma.base.arc-e\endcsname{68.1}
\expandafter\def\csname langci@comma.base.avg\endcsname{52.10}
\expandafter\def\csname langci@comma.base.boolq\endcsname{63.9}
\expandafter\def\csname langci@comma.base.change.arc-c\endcsname{\ensuremath{+3.5}}
\expandafter\def\csname langci@comma.base.change.arc-c.hi\endcsname{\ensuremath{+5.5}}
\expandafter\def\csname langci@comma.base.change.arc-c.lo\endcsname{\ensuremath{+1.4}}
\expandafter\def\csname langci@comma.base.change.arc-c.q\endcsname{0.005}
\expandafter\def\csname langci@comma.base.change.arc-e\endcsname{\ensuremath{+5.0}}
\expandafter\def\csname langci@comma.base.change.arc-e.hi\endcsname{\ensuremath{+6.5}}
\expandafter\def\csname langci@comma.base.change.arc-e.lo\endcsname{\ensuremath{+3.6}}
\expandafter\def\csname langci@comma.base.change.arc-e.q\endcsname{0.002}
\expandafter\def\csname langci@comma.base.change.avg\endcsname{\ensuremath{+2.05}}
\expandafter\def\csname langci@comma.base.change.avg.hi\endcsname{\ensuremath{+2.76}}
\expandafter\def\csname langci@comma.base.change.avg.lo\endcsname{\ensuremath{+1.38}}
\expandafter\def\csname langci@comma.base.change.avg.q\endcsname{0.002}
\expandafter\def\csname langci@comma.base.change.boolq\endcsname{\ensuremath{+0.7}}
\expandafter\def\csname langci@comma.base.change.boolq.hi\endcsname{\ensuremath{+2.3}}
\expandafter\def\csname langci@comma.base.change.boolq.lo\endcsname{\ensuremath{-0.6}}
\expandafter\def\csname langci@comma.base.change.boolq.q\endcsname{0.519}
\expandafter\def\csname langci@comma.base.change.copa\endcsname{\ensuremath{+6.0}}
\expandafter\def\csname langci@comma.base.change.copa.hi\endcsname{\ensuremath{+12.0}}
\expandafter\def\csname langci@comma.base.change.copa.lo\endcsname{\ensuremath{+1.0}}
\expandafter\def\csname langci@comma.base.change.copa.q\endcsname{0.095}
\expandafter\def\csname langci@comma.base.change.csqa\endcsname{\ensuremath{+2.4}}
\expandafter\def\csname langci@comma.base.change.csqa.hi\endcsname{\ensuremath{+4.9}}
\expandafter\def\csname langci@comma.base.change.csqa.lo\endcsname{\ensuremath{-0.2}}
\expandafter\def\csname langci@comma.base.change.csqa.q\endcsname{0.208}
\expandafter\def\csname langci@comma.base.change.hellas\endcsname{\ensuremath{-1.0}}
\expandafter\def\csname langci@comma.base.change.hellas.hi\endcsname{\ensuremath{-0.5}}
\expandafter\def\csname langci@comma.base.change.hellas.lo\endcsname{\ensuremath{-1.5}}
\expandafter\def\csname langci@comma.base.change.hellas.q\endcsname{0.002}
\expandafter\def\csname langci@comma.base.change.lambada\endcsname{\ensuremath{+2.7}}
\expandafter\def\csname langci@comma.base.change.lambada.hi\endcsname{\ensuremath{+3.6}}
\expandafter\def\csname langci@comma.base.change.lambada.lo\endcsname{\ensuremath{+1.7}}
\expandafter\def\csname langci@comma.base.change.lambada.q\endcsname{0.002}
\expandafter\def\csname langci@comma.base.change.mmlu\endcsname{\ensuremath{+0.3}}
\expandafter\def\csname langci@comma.base.change.mmlu.hi\endcsname{\ensuremath{+1.1}}
\expandafter\def\csname langci@comma.base.change.mmlu.lo\endcsname{\ensuremath{-0.6}}
\expandafter\def\csname langci@comma.base.change.mmlu.q\endcsname{0.802}
\expandafter\def\csname langci@comma.base.change.obqa\endcsname{\ensuremath{+0.8}}
\expandafter\def\csname langci@comma.base.change.obqa.hi\endcsname{\ensuremath{+2.8}}
\expandafter\def\csname langci@comma.base.change.obqa.lo\endcsname{\ensuremath{-1.0}}
\expandafter\def\csname langci@comma.base.change.obqa.q\endcsname{0.661}
\expandafter\def\csname langci@comma.base.change.piqa\endcsname{\ensuremath{+0.7}}
\expandafter\def\csname langci@comma.base.change.piqa.hi\endcsname{\ensuremath{+1.7}}
\expandafter\def\csname langci@comma.base.change.piqa.lo\endcsname{\ensuremath{-0.4}}
\expandafter\def\csname langci@comma.base.change.piqa.q\endcsname{0.443}
\expandafter\def\csname langci@comma.base.change.winog\endcsname{\ensuremath{+1.6}}
\expandafter\def\csname langci@comma.base.change.winog.hi\endcsname{\ensuremath{+3.6}}
\expandafter\def\csname langci@comma.base.change.winog.lo\endcsname{\ensuremath{-0.4}}
\expandafter\def\csname langci@comma.base.change.winog.q\endcsname{0.251}
\expandafter\def\csname langci@comma.base.copa\endcsname{76.0}
\expandafter\def\csname langci@comma.base.csqa\endcsname{22.8}
\expandafter\def\csname langci@comma.base.hellas\endcsname{52.5}
\expandafter\def\csname langci@comma.base.lambada\endcsname{57.2}
\expandafter\def\csname langci@comma.base.mmlu\endcsname{26.8}
\expandafter\def\csname langci@comma.base.obqa\endcsname{33.4}
\expandafter\def\csname langci@comma.base.piqa\endcsname{71.8}
\expandafter\def\csname langci@comma.base.winog\endcsname{60.9}
\expandafter\def\csname langci@comma.base4k.arc-c\endcsname{36.2}
\expandafter\def\csname langci@comma.base4k.arc-e\endcsname{63.1}
\expandafter\def\csname langci@comma.base4k.avg\endcsname{50.05}
\expandafter\def\csname langci@comma.base4k.boolq\endcsname{63.2}
\expandafter\def\csname langci@comma.base4k.copa\endcsname{70.0}
\expandafter\def\csname langci@comma.base4k.csqa\endcsname{20.4}
\expandafter\def\csname langci@comma.base4k.hellas\endcsname{53.5}
\expandafter\def\csname langci@comma.base4k.lambada\endcsname{54.5}
\expandafter\def\csname langci@comma.base4k.mmlu\endcsname{26.5}
\expandafter\def\csname langci@comma.base4k.obqa\endcsname{32.6}
\expandafter\def\csname langci@comma.base4k.piqa\endcsname{71.2}
\expandafter\def\csname langci@comma.base4k.winog\endcsname{59.3}
\expandafter\def\csname langci@comma.dpo-ot3.arc-c\endcsname{36.0}
\expandafter\def\csname langci@comma.dpo-ot3.arc-e\endcsname{65.8}
\expandafter\def\csname langci@comma.dpo-ot3.avg\endcsname{50.21}
\expandafter\def\csname langci@comma.dpo-ot3.boolq\endcsname{65.1}
\expandafter\def\csname langci@comma.dpo-ot3.change.arc-c\endcsname{\ensuremath{+0.2}}
\expandafter\def\csname langci@comma.dpo-ot3.change.arc-c.hi\endcsname{\ensuremath{+1.7}}
\expandafter\def\csname langci@comma.dpo-ot3.change.arc-c.lo\endcsname{\ensuremath{-1.5}}
\expandafter\def\csname langci@comma.dpo-ot3.change.arc-c.q\endcsname{0.984}
\expandafter\def\csname langci@comma.dpo-ot3.change.arc-e\endcsname{\ensuremath{+1.9}}
\expandafter\def\csname langci@comma.dpo-ot3.change.arc-e.hi\endcsname{\ensuremath{+3.0}}
\expandafter\def\csname langci@comma.dpo-ot3.change.arc-e.lo\endcsname{\ensuremath{+0.8}}
\expandafter\def\csname langci@comma.dpo-ot3.change.arc-e.q\endcsname{0.002}
\expandafter\def\csname langci@comma.dpo-ot3.change.avg\endcsname{\ensuremath{-1.14}}
\expandafter\def\csname langci@comma.dpo-ot3.change.avg.hi\endcsname{\ensuremath{-0.47}}
\expandafter\def\csname langci@comma.dpo-ot3.change.avg.lo\endcsname{\ensuremath{-1.79}}
\expandafter\def\csname langci@comma.dpo-ot3.change.avg.q\endcsname{0.004}
\expandafter\def\csname langci@comma.dpo-ot3.change.boolq\endcsname{\ensuremath{-2.1}}
\expandafter\def\csname langci@comma.dpo-ot3.change.boolq.hi\endcsname{\ensuremath{-0.7}}
\expandafter\def\csname langci@comma.dpo-ot3.change.boolq.lo\endcsname{\ensuremath{-3.5}}
\expandafter\def\csname langci@comma.dpo-ot3.change.boolq.q\endcsname{0.005}
\expandafter\def\csname langci@comma.dpo-ot3.change.copa\endcsname{\ensuremath{-1.0}}
\expandafter\def\csname langci@comma.dpo-ot3.change.copa.hi\endcsname{\ensuremath{+4.0}}
\expandafter\def\csname langci@comma.dpo-ot3.change.copa.lo\endcsname{\ensuremath{-6.0}}
\expandafter\def\csname langci@comma.dpo-ot3.change.copa.q\endcsname{0.984}
\expandafter\def\csname langci@comma.dpo-ot3.change.csqa\endcsname{\ensuremath{+1.6}}
\expandafter\def\csname langci@comma.dpo-ot3.change.csqa.hi\endcsname{\ensuremath{+4.3}}
\expandafter\def\csname langci@comma.dpo-ot3.change.csqa.lo\endcsname{\ensuremath{-1.2}}
\expandafter\def\csname langci@comma.dpo-ot3.change.csqa.q\endcsname{0.499}
\expandafter\def\csname langci@comma.dpo-ot3.change.hellas\endcsname{\ensuremath{-2.4}}
\expandafter\def\csname langci@comma.dpo-ot3.change.hellas.hi\endcsname{\ensuremath{-1.9}}
\expandafter\def\csname langci@comma.dpo-ot3.change.hellas.lo\endcsname{\ensuremath{-2.9}}
\expandafter\def\csname langci@comma.dpo-ot3.change.hellas.q\endcsname{0.002}
\expandafter\def\csname langci@comma.dpo-ot3.change.lambada\endcsname{\ensuremath{-7.2}}
\expandafter\def\csname langci@comma.dpo-ot3.change.lambada.hi\endcsname{\ensuremath{-6.2}}
\expandafter\def\csname langci@comma.dpo-ot3.change.lambada.lo\endcsname{\ensuremath{-8.1}}
\expandafter\def\csname langci@comma.dpo-ot3.change.lambada.q\endcsname{0.002}
\expandafter\def\csname langci@comma.dpo-ot3.change.mmlu\endcsname{\ensuremath{+0.8}}
\expandafter\def\csname langci@comma.dpo-ot3.change.mmlu.hi\endcsname{\ensuremath{+1.7}}
\expandafter\def\csname langci@comma.dpo-ot3.change.mmlu.lo\endcsname{\ensuremath{-0.2}}
\expandafter\def\csname langci@comma.dpo-ot3.change.mmlu.q\endcsname{0.233}
\expandafter\def\csname langci@comma.dpo-ot3.change.obqa\endcsname{\ensuremath{-0.2}}
\expandafter\def\csname langci@comma.dpo-ot3.change.obqa.hi\endcsname{\ensuremath{+1.8}}
\expandafter\def\csname langci@comma.dpo-ot3.change.obqa.lo\endcsname{\ensuremath{-2.2}}
\expandafter\def\csname langci@comma.dpo-ot3.change.obqa.q\endcsname{0.984}
\expandafter\def\csname langci@comma.dpo-ot3.change.piqa\endcsname{\ensuremath{-1.4}}
\expandafter\def\csname langci@comma.dpo-ot3.change.piqa.hi\endcsname{\ensuremath{-0.4}}
\expandafter\def\csname langci@comma.dpo-ot3.change.piqa.lo\endcsname{\ensuremath{-2.4}}
\expandafter\def\csname langci@comma.dpo-ot3.change.piqa.q\endcsname{0.032}
\expandafter\def\csname langci@comma.dpo-ot3.change.winog\endcsname{\ensuremath{-2.6}}
\expandafter\def\csname langci@comma.dpo-ot3.change.winog.hi\endcsname{\ensuremath{-0.8}}
\expandafter\def\csname langci@comma.dpo-ot3.change.winog.lo\endcsname{\ensuremath{-4.5}}
\expandafter\def\csname langci@comma.dpo-ot3.change.winog.q\endcsname{0.028}
\expandafter\def\csname langci@comma.dpo-ot3.copa\endcsname{73.0}
\expandafter\def\csname langci@comma.dpo-ot3.csqa\endcsname{22.0}
\expandafter\def\csname langci@comma.dpo-ot3.from-base.arc-c\endcsname{\ensuremath{-3.7}}
\expandafter\def\csname langci@comma.dpo-ot3.from-base.arc-c.hi\endcsname{\ensuremath{-1.8}}
\expandafter\def\csname langci@comma.dpo-ot3.from-base.arc-c.lo\endcsname{\ensuremath{-5.5}}
\expandafter\def\csname langci@comma.dpo-ot3.from-base.arc-c.q\endcsname{0.002}
\expandafter\def\csname langci@comma.dpo-ot3.from-base.arc-e\endcsname{\ensuremath{-2.3}}
\expandafter\def\csname langci@comma.dpo-ot3.from-base.arc-e.hi\endcsname{\ensuremath{-1.0}}
\expandafter\def\csname langci@comma.dpo-ot3.from-base.arc-e.lo\endcsname{\ensuremath{-3.7}}
\expandafter\def\csname langci@comma.dpo-ot3.from-base.arc-e.q\endcsname{0.002}
\expandafter\def\csname langci@comma.dpo-ot3.from-base.avg\endcsname{\ensuremath{-1.89}}
\expandafter\def\csname langci@comma.dpo-ot3.from-base.avg.hi\endcsname{\ensuremath{-1.28}}
\expandafter\def\csname langci@comma.dpo-ot3.from-base.avg.lo\endcsname{\ensuremath{-2.55}}
\expandafter\def\csname langci@comma.dpo-ot3.from-base.avg.q\endcsname{0.002}
\expandafter\def\csname langci@comma.dpo-ot3.from-base.boolq\endcsname{\ensuremath{+1.1}}
\expandafter\def\csname langci@comma.dpo-ot3.from-base.boolq.hi\endcsname{\ensuremath{+2.7}}
\expandafter\def\csname langci@comma.dpo-ot3.from-base.boolq.lo\endcsname{\ensuremath{-0.4}}
\expandafter\def\csname langci@comma.dpo-ot3.from-base.boolq.q\endcsname{0.268}
\expandafter\def\csname langci@comma.dpo-ot3.from-base.copa\endcsname{\ensuremath{-3.0}}
\expandafter\def\csname langci@comma.dpo-ot3.from-base.copa.hi\endcsname{\ensuremath{+1.0}}
\expandafter\def\csname langci@comma.dpo-ot3.from-base.copa.lo\endcsname{\ensuremath{-8.0}}
\expandafter\def\csname langci@comma.dpo-ot3.from-base.copa.q\endcsname{0.444}
\expandafter\def\csname langci@comma.dpo-ot3.from-base.csqa\endcsname{\ensuremath{-0.7}}
\expandafter\def\csname langci@comma.dpo-ot3.from-base.csqa.hi\endcsname{\ensuremath{+2.2}}
\expandafter\def\csname langci@comma.dpo-ot3.from-base.csqa.lo\endcsname{\ensuremath{-3.8}}
\expandafter\def\csname langci@comma.dpo-ot3.from-base.csqa.q\endcsname{0.838}
\expandafter\def\csname langci@comma.dpo-ot3.from-base.hellas\endcsname{\ensuremath{-1.4}}
\expandafter\def\csname langci@comma.dpo-ot3.from-base.hellas.hi\endcsname{\ensuremath{-0.8}}
\expandafter\def\csname langci@comma.dpo-ot3.from-base.hellas.lo\endcsname{\ensuremath{-2.0}}
\expandafter\def\csname langci@comma.dpo-ot3.from-base.hellas.q\endcsname{0.002}
\expandafter\def\csname langci@comma.dpo-ot3.from-base.lambada\endcsname{\ensuremath{-7.9}}
\expandafter\def\csname langci@comma.dpo-ot3.from-base.lambada.hi\endcsname{\ensuremath{-6.8}}
\expandafter\def\csname langci@comma.dpo-ot3.from-base.lambada.lo\endcsname{\ensuremath{-8.9}}
\expandafter\def\csname langci@comma.dpo-ot3.from-base.lambada.q\endcsname{0.002}
\expandafter\def\csname langci@comma.dpo-ot3.from-base.mmlu\endcsname{\ensuremath{+0.7}}
\expandafter\def\csname langci@comma.dpo-ot3.from-base.mmlu.hi\endcsname{\ensuremath{+1.6}}
\expandafter\def\csname langci@comma.dpo-ot3.from-base.mmlu.lo\endcsname{\ensuremath{-0.2}}
\expandafter\def\csname langci@comma.dpo-ot3.from-base.mmlu.q\endcsname{0.233}
\expandafter\def\csname langci@comma.dpo-ot3.from-base.obqa\endcsname{\ensuremath{+0.0}}
\expandafter\def\csname langci@comma.dpo-ot3.from-base.obqa.hi\endcsname{\ensuremath{+2.2}}
\expandafter\def\csname langci@comma.dpo-ot3.from-base.obqa.lo\endcsname{\ensuremath{-2.0}}
\expandafter\def\csname langci@comma.dpo-ot3.from-base.obqa.q\endcsname{1.000}
\expandafter\def\csname langci@comma.dpo-ot3.from-base.piqa\endcsname{\ensuremath{-1.7}}
\expandafter\def\csname langci@comma.dpo-ot3.from-base.piqa.hi\endcsname{\ensuremath{-0.5}}
\expandafter\def\csname langci@comma.dpo-ot3.from-base.piqa.lo\endcsname{\ensuremath{-2.9}}
\expandafter\def\csname langci@comma.dpo-ot3.from-base.piqa.q\endcsname{0.020}
\expandafter\def\csname langci@comma.dpo-ot3.from-base.winog\endcsname{\ensuremath{-2.0}}
\expandafter\def\csname langci@comma.dpo-ot3.from-base.winog.hi\endcsname{\ensuremath{+0.2}}
\expandafter\def\csname langci@comma.dpo-ot3.from-base.winog.lo\endcsname{\ensuremath{-4.1}}
\expandafter\def\csname langci@comma.dpo-ot3.from-base.winog.q\endcsname{0.177}
\expandafter\def\csname langci@comma.dpo-ot3.hellas\endcsname{51.1}
\expandafter\def\csname langci@comma.dpo-ot3.lambada\endcsname{49.3}
\expandafter\def\csname langci@comma.dpo-ot3.mmlu\endcsname{27.5}
\expandafter\def\csname langci@comma.dpo-ot3.obqa\endcsname{33.4}
\expandafter\def\csname langci@comma.dpo-ot3.piqa\endcsname{70.1}
\expandafter\def\csname langci@comma.dpo-ot3.winog\endcsname{58.9}
\expandafter\def\csname langci@comma.dpo.arc-c\endcsname{35.8}
\expandafter\def\csname langci@comma.dpo.arc-e\endcsname{63.9}
\expandafter\def\csname langci@comma.dpo.avg\endcsname{51.34}
\expandafter\def\csname langci@comma.dpo.boolq\endcsname{67.2}
\expandafter\def\csname langci@comma.dpo.change.arc-c\endcsname{\ensuremath{+0.2}}
\expandafter\def\csname langci@comma.dpo.change.arc-c.hi\endcsname{\ensuremath{+0.6}}
\expandafter\def\csname langci@comma.dpo.change.arc-c.lo\endcsname{\ensuremath{-0.3}}
\expandafter\def\csname langci@comma.dpo.change.arc-c.q\endcsname{0.743}
\expandafter\def\csname langci@comma.dpo.change.arc-e\endcsname{\ensuremath{+0.2}}
\expandafter\def\csname langci@comma.dpo.change.arc-e.hi\endcsname{\ensuremath{+0.5}}
\expandafter\def\csname langci@comma.dpo.change.arc-e.lo\endcsname{\ensuremath{+0.0}}
\expandafter\def\csname langci@comma.dpo.change.arc-e.q\endcsname{0.233}
\expandafter\def\csname langci@comma.dpo.change.avg\endcsname{\ensuremath{+0.20}}
\expandafter\def\csname langci@comma.dpo.change.avg.hi\endcsname{\ensuremath{+0.42}}
\expandafter\def\csname langci@comma.dpo.change.avg.lo\endcsname{\ensuremath{+0.04}}
\expandafter\def\csname langci@comma.dpo.change.avg.q\endcsname{0.007}
\expandafter\def\csname langci@comma.dpo.change.boolq\endcsname{\ensuremath{+0.4}}
\expandafter\def\csname langci@comma.dpo.change.boolq.hi\endcsname{\ensuremath{+0.7}}
\expandafter\def\csname langci@comma.dpo.change.boolq.lo\endcsname{\ensuremath{+0.1}}
\expandafter\def\csname langci@comma.dpo.change.boolq.q\endcsname{0.026}
\expandafter\def\csname langci@comma.dpo.change.copa\endcsname{\ensuremath{+1.0}}
\expandafter\def\csname langci@comma.dpo.change.copa.hi\endcsname{\ensuremath{+3.0}}
\expandafter\def\csname langci@comma.dpo.change.copa.lo\endcsname{\ensuremath{+0.0}}
\expandafter\def\csname langci@comma.dpo.change.copa.q\endcsname{0.960}
\expandafter\def\csname langci@comma.dpo.change.csqa\endcsname{\ensuremath{-0.1}}
\expandafter\def\csname langci@comma.dpo.change.csqa.hi\endcsname{\ensuremath{+0.4}}
\expandafter\def\csname langci@comma.dpo.change.csqa.lo\endcsname{\ensuremath{-0.6}}
\expandafter\def\csname langci@comma.dpo.change.csqa.q\endcsname{0.984}
\expandafter\def\csname langci@comma.dpo.change.hellas\endcsname{\ensuremath{+0.2}}
\expandafter\def\csname langci@comma.dpo.change.hellas.hi\endcsname{\ensuremath{+0.3}}
\expandafter\def\csname langci@comma.dpo.change.hellas.lo\endcsname{\ensuremath{+0.1}}
\expandafter\def\csname langci@comma.dpo.change.hellas.q\endcsname{0.002}
\expandafter\def\csname langci@comma.dpo.change.lambada\endcsname{\ensuremath{+0.1}}
\expandafter\def\csname langci@comma.dpo.change.lambada.hi\endcsname{\ensuremath{+0.3}}
\expandafter\def\csname langci@comma.dpo.change.lambada.lo\endcsname{\ensuremath{+0.0}}
\expandafter\def\csname langci@comma.dpo.change.lambada.q\endcsname{0.233}
\expandafter\def\csname langci@comma.dpo.change.mmlu\endcsname{\ensuremath{+0.0}}
\expandafter\def\csname langci@comma.dpo.change.mmlu.hi\endcsname{\ensuremath{+0.1}}
\expandafter\def\csname langci@comma.dpo.change.mmlu.lo\endcsname{\ensuremath{-0.1}}
\expandafter\def\csname langci@comma.dpo.change.mmlu.q\endcsname{0.960}
\expandafter\def\csname langci@comma.dpo.change.obqa\endcsname{\ensuremath{+0.0}}
\expandafter\def\csname langci@comma.dpo.change.obqa.hi\endcsname{\ensuremath{+0.0}}
\expandafter\def\csname langci@comma.dpo.change.obqa.lo\endcsname{\ensuremath{+0.0}}
\expandafter\def\csname langci@comma.dpo.change.obqa.q\endcsname{1.000}
\expandafter\def\csname langci@comma.dpo.change.piqa\endcsname{\ensuremath{+0.0}}
\expandafter\def\csname langci@comma.dpo.change.piqa.hi\endcsname{\ensuremath{+0.2}}
\expandafter\def\csname langci@comma.dpo.change.piqa.lo\endcsname{\ensuremath{-0.2}}
\expandafter\def\csname langci@comma.dpo.change.piqa.q\endcsname{1.000}
\expandafter\def\csname langci@comma.dpo.change.winog\endcsname{\ensuremath{+0.2}}
\expandafter\def\csname langci@comma.dpo.change.winog.hi\endcsname{\ensuremath{+0.4}}
\expandafter\def\csname langci@comma.dpo.change.winog.lo\endcsname{\ensuremath{+0.0}}
\expandafter\def\csname langci@comma.dpo.change.winog.q\endcsname{0.415}
\expandafter\def\csname langci@comma.dpo.copa\endcsname{74.0}
\expandafter\def\csname langci@comma.dpo.csqa\endcsname{20.5}
\expandafter\def\csname langci@comma.dpo.from-base.arc-c\endcsname{\ensuremath{-3.8}}
\expandafter\def\csname langci@comma.dpo.from-base.arc-c.hi\endcsname{\ensuremath{-2.0}}
\expandafter\def\csname langci@comma.dpo.from-base.arc-c.lo\endcsname{\ensuremath{-5.7}}
\expandafter\def\csname langci@comma.dpo.from-base.arc-c.q\endcsname{0.002}
\expandafter\def\csname langci@comma.dpo.from-base.arc-e\endcsname{\ensuremath{-4.2}}
\expandafter\def\csname langci@comma.dpo.from-base.arc-e.hi\endcsname{\ensuremath{-2.9}}
\expandafter\def\csname langci@comma.dpo.from-base.arc-e.lo\endcsname{\ensuremath{-5.6}}
\expandafter\def\csname langci@comma.dpo.from-base.arc-e.q\endcsname{0.002}
\expandafter\def\csname langci@comma.dpo.from-base.avg\endcsname{\ensuremath{-0.75}}
\expandafter\def\csname langci@comma.dpo.from-base.avg.hi\endcsname{\ensuremath{-0.13}}
\expandafter\def\csname langci@comma.dpo.from-base.avg.lo\endcsname{\ensuremath{-1.37}}
\expandafter\def\csname langci@comma.dpo.from-base.avg.q\endcsname{0.018}
\expandafter\def\csname langci@comma.dpo.from-base.boolq\endcsname{\ensuremath{+3.2}}
\expandafter\def\csname langci@comma.dpo.from-base.boolq.hi\endcsname{\ensuremath{+4.8}}
\expandafter\def\csname langci@comma.dpo.from-base.boolq.lo\endcsname{\ensuremath{+1.7}}
\expandafter\def\csname langci@comma.dpo.from-base.boolq.q\endcsname{0.002}
\expandafter\def\csname langci@comma.dpo.from-base.copa\endcsname{\ensuremath{-2.0}}
\expandafter\def\csname langci@comma.dpo.from-base.copa.hi\endcsname{\ensuremath{+3.0}}
\expandafter\def\csname langci@comma.dpo.from-base.copa.lo\endcsname{\ensuremath{-7.0}}
\expandafter\def\csname langci@comma.dpo.from-base.copa.q\endcsname{0.743}
\expandafter\def\csname langci@comma.dpo.from-base.csqa\endcsname{\ensuremath{-2.3}}
\expandafter\def\csname langci@comma.dpo.from-base.csqa.hi\endcsname{\ensuremath{+0.4}}
\expandafter\def\csname langci@comma.dpo.from-base.csqa.lo\endcsname{\ensuremath{-5.1}}
\expandafter\def\csname langci@comma.dpo.from-base.csqa.q\endcsname{0.233}
\expandafter\def\csname langci@comma.dpo.from-base.hellas\endcsname{\ensuremath{+1.0}}
\expandafter\def\csname langci@comma.dpo.from-base.hellas.hi\endcsname{\ensuremath{+1.5}}
\expandafter\def\csname langci@comma.dpo.from-base.hellas.lo\endcsname{\ensuremath{+0.6}}
\expandafter\def\csname langci@comma.dpo.from-base.hellas.q\endcsname{0.002}
\expandafter\def\csname langci@comma.dpo.from-base.lambada\endcsname{\ensuremath{-0.7}}
\expandafter\def\csname langci@comma.dpo.from-base.lambada.hi\endcsname{\ensuremath{+0.1}}
\expandafter\def\csname langci@comma.dpo.from-base.lambada.lo\endcsname{\ensuremath{-1.4}}
\expandafter\def\csname langci@comma.dpo.from-base.lambada.q\endcsname{0.177}
\expandafter\def\csname langci@comma.dpo.from-base.mmlu\endcsname{\ensuremath{+0.0}}
\expandafter\def\csname langci@comma.dpo.from-base.mmlu.hi\endcsname{\ensuremath{+0.7}}
\expandafter\def\csname langci@comma.dpo.from-base.mmlu.lo\endcsname{\ensuremath{-0.7}}
\expandafter\def\csname langci@comma.dpo.from-base.mmlu.q\endcsname{0.984}
\expandafter\def\csname langci@comma.dpo.from-base.obqa\endcsname{\ensuremath{+0.2}}
\expandafter\def\csname langci@comma.dpo.from-base.obqa.hi\endcsname{\ensuremath{+2.0}}
\expandafter\def\csname langci@comma.dpo.from-base.obqa.lo\endcsname{\ensuremath{-1.6}}
\expandafter\def\csname langci@comma.dpo.from-base.obqa.q\endcsname{0.984}
\expandafter\def\csname langci@comma.dpo.from-base.piqa\endcsname{\ensuremath{-0.3}}
\expandafter\def\csname langci@comma.dpo.from-base.piqa.hi\endcsname{\ensuremath{+0.5}}
\expandafter\def\csname langci@comma.dpo.from-base.piqa.lo\endcsname{\ensuremath{-1.2}}
\expandafter\def\csname langci@comma.dpo.from-base.piqa.q\endcsname{0.710}
\expandafter\def\csname langci@comma.dpo.from-base.winog\endcsname{\ensuremath{+0.6}}
\expandafter\def\csname langci@comma.dpo.from-base.winog.hi\endcsname{\ensuremath{+2.4}}
\expandafter\def\csname langci@comma.dpo.from-base.winog.lo\endcsname{\ensuremath{-1.0}}
\expandafter\def\csname langci@comma.dpo.from-base.winog.q\endcsname{0.710}
\expandafter\def\csname langci@comma.dpo.hellas\endcsname{53.5}
\expandafter\def\csname langci@comma.dpo.lambada\endcsname{56.5}
\expandafter\def\csname langci@comma.dpo.mmlu\endcsname{26.7}
\expandafter\def\csname langci@comma.dpo.obqa\endcsname{33.6}
\expandafter\def\csname langci@comma.dpo.piqa\endcsname{71.5}
\expandafter\def\csname langci@comma.dpo.winog\endcsname{61.5}
\expandafter\def\csname langci@comma.sft-ot3.arc-c\endcsname{38.0}
\expandafter\def\csname langci@comma.sft-ot3.arc-e\endcsname{66.5}
\expandafter\def\csname langci@comma.sft-ot3.avg\endcsname{51.30}
\expandafter\def\csname langci@comma.sft-ot3.boolq\endcsname{66.1}
\expandafter\def\csname langci@comma.sft-ot3.change.arc-c\endcsname{\ensuremath{+2.3}}
\expandafter\def\csname langci@comma.sft-ot3.change.arc-c.hi\endcsname{\ensuremath{+4.0}}
\expandafter\def\csname langci@comma.sft-ot3.change.arc-c.lo\endcsname{\ensuremath{+0.6}}
\expandafter\def\csname langci@comma.sft-ot3.change.arc-c.q\endcsname{0.032}
\expandafter\def\csname langci@comma.sft-ot3.change.arc-e\endcsname{\ensuremath{+2.7}}
\expandafter\def\csname langci@comma.sft-ot3.change.arc-e.hi\endcsname{\ensuremath{+3.8}}
\expandafter\def\csname langci@comma.sft-ot3.change.arc-e.lo\endcsname{\ensuremath{+1.7}}
\expandafter\def\csname langci@comma.sft-ot3.change.arc-e.q\endcsname{0.002}
\expandafter\def\csname langci@comma.sft-ot3.change.avg\endcsname{\ensuremath{+0.16}}
\expandafter\def\csname langci@comma.sft-ot3.change.avg.hi\endcsname{\ensuremath{+0.71}}
\expandafter\def\csname langci@comma.sft-ot3.change.avg.lo\endcsname{\ensuremath{-0.42}}
\expandafter\def\csname langci@comma.sft-ot3.change.avg.q\endcsname{0.612}
\expandafter\def\csname langci@comma.sft-ot3.change.boolq\endcsname{\ensuremath{-0.6}}
\expandafter\def\csname langci@comma.sft-ot3.change.boolq.hi\endcsname{\ensuremath{+0.6}}
\expandafter\def\csname langci@comma.sft-ot3.change.boolq.lo\endcsname{\ensuremath{-1.8}}
\expandafter\def\csname langci@comma.sft-ot3.change.boolq.q\endcsname{0.519}
\expandafter\def\csname langci@comma.sft-ot3.change.copa\endcsname{\ensuremath{-2.0}}
\expandafter\def\csname langci@comma.sft-ot3.change.copa.hi\endcsname{\ensuremath{+2.0}}
\expandafter\def\csname langci@comma.sft-ot3.change.copa.lo\endcsname{\ensuremath{-6.0}}
\expandafter\def\csname langci@comma.sft-ot3.change.copa.q\endcsname{0.638}
\expandafter\def\csname langci@comma.sft-ot3.change.csqa\endcsname{\ensuremath{+1.1}}
\expandafter\def\csname langci@comma.sft-ot3.change.csqa.hi\endcsname{\ensuremath{+3.7}}
\expandafter\def\csname langci@comma.sft-ot3.change.csqa.lo\endcsname{\ensuremath{-1.5}}
\expandafter\def\csname langci@comma.sft-ot3.change.csqa.q\endcsname{0.648}
\expandafter\def\csname langci@comma.sft-ot3.change.hellas\endcsname{\ensuremath{+0.4}}
\expandafter\def\csname langci@comma.sft-ot3.change.hellas.hi\endcsname{\ensuremath{+0.9}}
\expandafter\def\csname langci@comma.sft-ot3.change.hellas.lo\endcsname{\ensuremath{+0.0}}
\expandafter\def\csname langci@comma.sft-ot3.change.hellas.q\endcsname{0.167}
\expandafter\def\csname langci@comma.sft-ot3.change.lambada\endcsname{\ensuremath{-2.7}}
\expandafter\def\csname langci@comma.sft-ot3.change.lambada.hi\endcsname{\ensuremath{-2.0}}
\expandafter\def\csname langci@comma.sft-ot3.change.lambada.lo\endcsname{\ensuremath{-3.5}}
\expandafter\def\csname langci@comma.sft-ot3.change.lambada.q\endcsname{0.002}
\expandafter\def\csname langci@comma.sft-ot3.change.mmlu\endcsname{\ensuremath{+0.8}}
\expandafter\def\csname langci@comma.sft-ot3.change.mmlu.hi\endcsname{\ensuremath{+1.7}}
\expandafter\def\csname langci@comma.sft-ot3.change.mmlu.lo\endcsname{\ensuremath{-0.1}}
\expandafter\def\csname langci@comma.sft-ot3.change.mmlu.q\endcsname{0.177}
\expandafter\def\csname langci@comma.sft-ot3.change.obqa\endcsname{\ensuremath{+0.2}}
\expandafter\def\csname langci@comma.sft-ot3.change.obqa.hi\endcsname{\ensuremath{+2.2}}
\expandafter\def\csname langci@comma.sft-ot3.change.obqa.lo\endcsname{\ensuremath{-1.8}}
\expandafter\def\csname langci@comma.sft-ot3.change.obqa.q\endcsname{0.984}
\expandafter\def\csname langci@comma.sft-ot3.change.piqa\endcsname{\ensuremath{-0.1}}
\expandafter\def\csname langci@comma.sft-ot3.change.piqa.hi\endcsname{\ensuremath{+0.8}}
\expandafter\def\csname langci@comma.sft-ot3.change.piqa.lo\endcsname{\ensuremath{-1.0}}
\expandafter\def\csname langci@comma.sft-ot3.change.piqa.q\endcsname{0.960}
\expandafter\def\csname langci@comma.sft-ot3.change.winog\endcsname{\ensuremath{-0.4}}
\expandafter\def\csname langci@comma.sft-ot3.change.winog.hi\endcsname{\ensuremath{+1.2}}
\expandafter\def\csname langci@comma.sft-ot3.change.winog.lo\endcsname{\ensuremath{-2.0}}
\expandafter\def\csname langci@comma.sft-ot3.change.winog.q\endcsname{0.838}
\expandafter\def\csname langci@comma.sft-ot3.copa\endcsname{71.0}
\expandafter\def\csname langci@comma.sft-ot3.csqa\endcsname{21.6}
\expandafter\def\csname langci@comma.sft-ot3.from-base.arc-c\endcsname{\ensuremath{-1.7}}
\expandafter\def\csname langci@comma.sft-ot3.from-base.arc-c.hi\endcsname{\ensuremath{+0.0}}
\expandafter\def\csname langci@comma.sft-ot3.from-base.arc-c.lo\endcsname{\ensuremath{-3.6}}
\expandafter\def\csname langci@comma.sft-ot3.from-base.arc-c.q\endcsname{0.147}
\expandafter\def\csname langci@comma.sft-ot3.from-base.arc-e\endcsname{\ensuremath{-1.7}}
\expandafter\def\csname langci@comma.sft-ot3.from-base.arc-e.hi\endcsname{\ensuremath{-0.6}}
\expandafter\def\csname langci@comma.sft-ot3.from-base.arc-e.lo\endcsname{\ensuremath{-2.9}}
\expandafter\def\csname langci@comma.sft-ot3.from-base.arc-e.q\endcsname{0.008}
\expandafter\def\csname langci@comma.sft-ot3.from-base.avg\endcsname{\ensuremath{-0.80}}
\expandafter\def\csname langci@comma.sft-ot3.from-base.avg.hi\endcsname{\ensuremath{-0.18}}
\expandafter\def\csname langci@comma.sft-ot3.from-base.avg.lo\endcsname{\ensuremath{-1.45}}
\expandafter\def\csname langci@comma.sft-ot3.from-base.avg.q\endcsname{0.010}
\expandafter\def\csname langci@comma.sft-ot3.from-base.boolq\endcsname{\ensuremath{+2.2}}
\expandafter\def\csname langci@comma.sft-ot3.from-base.boolq.hi\endcsname{\ensuremath{+3.7}}
\expandafter\def\csname langci@comma.sft-ot3.from-base.boolq.lo\endcsname{\ensuremath{+0.7}}
\expandafter\def\csname langci@comma.sft-ot3.from-base.boolq.q\endcsname{0.008}
\expandafter\def\csname langci@comma.sft-ot3.from-base.copa\endcsname{\ensuremath{-5.0}}
\expandafter\def\csname langci@comma.sft-ot3.from-base.copa.hi\endcsname{\ensuremath{+0.0}}
\expandafter\def\csname langci@comma.sft-ot3.from-base.copa.lo\endcsname{\ensuremath{-11.0}}
\expandafter\def\csname langci@comma.sft-ot3.from-base.copa.q\endcsname{0.177}
\expandafter\def\csname langci@comma.sft-ot3.from-base.csqa\endcsname{\ensuremath{-1.1}}
\expandafter\def\csname langci@comma.sft-ot3.from-base.csqa.hi\endcsname{\ensuremath{+1.3}}
\expandafter\def\csname langci@comma.sft-ot3.from-base.csqa.lo\endcsname{\ensuremath{-3.6}}
\expandafter\def\csname langci@comma.sft-ot3.from-base.csqa.q\endcsname{0.540}
\expandafter\def\csname langci@comma.sft-ot3.from-base.hellas\endcsname{\ensuremath{+1.3}}
\expandafter\def\csname langci@comma.sft-ot3.from-base.hellas.hi\endcsname{\ensuremath{+1.8}}
\expandafter\def\csname langci@comma.sft-ot3.from-base.hellas.lo\endcsname{\ensuremath{+0.7}}
\expandafter\def\csname langci@comma.sft-ot3.from-base.hellas.q\endcsname{0.002}
\expandafter\def\csname langci@comma.sft-ot3.from-base.lambada\endcsname{\ensuremath{-3.5}}
\expandafter\def\csname langci@comma.sft-ot3.from-base.lambada.hi\endcsname{\ensuremath{-2.6}}
\expandafter\def\csname langci@comma.sft-ot3.from-base.lambada.lo\endcsname{\ensuremath{-4.4}}
\expandafter\def\csname langci@comma.sft-ot3.from-base.lambada.q\endcsname{0.002}
\expandafter\def\csname langci@comma.sft-ot3.from-base.mmlu\endcsname{\ensuremath{+0.8}}
\expandafter\def\csname langci@comma.sft-ot3.from-base.mmlu.hi\endcsname{\ensuremath{+1.7}}
\expandafter\def\csname langci@comma.sft-ot3.from-base.mmlu.lo\endcsname{\ensuremath{-0.1}}
\expandafter\def\csname langci@comma.sft-ot3.from-base.mmlu.q\endcsname{0.177}
\expandafter\def\csname langci@comma.sft-ot3.from-base.obqa\endcsname{\ensuremath{+0.4}}
\expandafter\def\csname langci@comma.sft-ot3.from-base.obqa.hi\endcsname{\ensuremath{+2.2}}
\expandafter\def\csname langci@comma.sft-ot3.from-base.obqa.lo\endcsname{\ensuremath{-1.6}}
\expandafter\def\csname langci@comma.sft-ot3.from-base.obqa.q\endcsname{0.953}
\expandafter\def\csname langci@comma.sft-ot3.from-base.piqa\endcsname{\ensuremath{-0.4}}
\expandafter\def\csname langci@comma.sft-ot3.from-base.piqa.hi\endcsname{\ensuremath{+0.6}}
\expandafter\def\csname langci@comma.sft-ot3.from-base.piqa.lo\endcsname{\ensuremath{-1.5}}
\expandafter\def\csname langci@comma.sft-ot3.from-base.piqa.q\endcsname{0.646}
\expandafter\def\csname langci@comma.sft-ot3.from-base.winog\endcsname{\ensuremath{+0.1}}
\expandafter\def\csname langci@comma.sft-ot3.from-base.winog.hi\endcsname{\ensuremath{+2.0}}
\expandafter\def\csname langci@comma.sft-ot3.from-base.winog.lo\endcsname{\ensuremath{-1.9}}
\expandafter\def\csname langci@comma.sft-ot3.from-base.winog.q\endcsname{0.984}
\expandafter\def\csname langci@comma.sft-ot3.hellas\endcsname{53.8}
\expandafter\def\csname langci@comma.sft-ot3.lambada\endcsname{53.7}
\expandafter\def\csname langci@comma.sft-ot3.mmlu\endcsname{27.6}
\expandafter\def\csname langci@comma.sft-ot3.obqa\endcsname{33.8}
\expandafter\def\csname langci@comma.sft-ot3.piqa\endcsname{71.4}
\expandafter\def\csname langci@comma.sft-ot3.winog\endcsname{60.9}
\expandafter\def\csname langci@comma.sft.arc-c\endcsname{35.7}
\expandafter\def\csname langci@comma.sft.arc-e\endcsname{63.7}
\expandafter\def\csname langci@comma.sft.avg\endcsname{51.15}
\expandafter\def\csname langci@comma.sft.boolq\endcsname{66.8}
\expandafter\def\csname langci@comma.sft.change.arc-c\endcsname{\ensuremath{-4.0}}
\expandafter\def\csname langci@comma.sft.change.arc-c.hi\endcsname{\ensuremath{-2.2}}
\expandafter\def\csname langci@comma.sft.change.arc-c.lo\endcsname{\ensuremath{-5.9}}
\expandafter\def\csname langci@comma.sft.change.arc-c.q\endcsname{0.002}
\expandafter\def\csname langci@comma.sft.change.arc-e\endcsname{\ensuremath{-4.4}}
\expandafter\def\csname langci@comma.sft.change.arc-e.hi\endcsname{\ensuremath{-3.1}}
\expandafter\def\csname langci@comma.sft.change.arc-e.lo\endcsname{\ensuremath{-5.7}}
\expandafter\def\csname langci@comma.sft.change.arc-e.q\endcsname{0.002}
\expandafter\def\csname langci@comma.sft.change.avg\endcsname{\ensuremath{-0.95}}
\expandafter\def\csname langci@comma.sft.change.avg.hi\endcsname{\ensuremath{-0.29}}
\expandafter\def\csname langci@comma.sft.change.avg.lo\endcsname{\ensuremath{-1.58}}
\expandafter\def\csname langci@comma.sft.change.avg.q\endcsname{0.005}
\expandafter\def\csname langci@comma.sft.change.boolq\endcsname{\ensuremath{+2.8}}
\expandafter\def\csname langci@comma.sft.change.boolq.hi\endcsname{\ensuremath{+4.4}}
\expandafter\def\csname langci@comma.sft.change.boolq.lo\endcsname{\ensuremath{+1.3}}
\expandafter\def\csname langci@comma.sft.change.boolq.q\endcsname{0.002}
\expandafter\def\csname langci@comma.sft.change.copa\endcsname{\ensuremath{-3.0}}
\expandafter\def\csname langci@comma.sft.change.copa.hi\endcsname{\ensuremath{+2.0}}
\expandafter\def\csname langci@comma.sft.change.copa.lo\endcsname{\ensuremath{-8.0}}
\expandafter\def\csname langci@comma.sft.change.copa.q\endcsname{0.564}
\expandafter\def\csname langci@comma.sft.change.csqa\endcsname{\ensuremath{-2.2}}
\expandafter\def\csname langci@comma.sft.change.csqa.hi\endcsname{\ensuremath{+0.6}}
\expandafter\def\csname langci@comma.sft.change.csqa.lo\endcsname{\ensuremath{-4.9}}
\expandafter\def\csname langci@comma.sft.change.csqa.q\endcsname{0.251}
\expandafter\def\csname langci@comma.sft.change.hellas\endcsname{\ensuremath{+0.8}}
\expandafter\def\csname langci@comma.sft.change.hellas.hi\endcsname{\ensuremath{+1.3}}
\expandafter\def\csname langci@comma.sft.change.hellas.lo\endcsname{\ensuremath{+0.4}}
\expandafter\def\csname langci@comma.sft.change.hellas.q\endcsname{0.002}
\expandafter\def\csname langci@comma.sft.change.lambada\endcsname{\ensuremath{-0.8}}
\expandafter\def\csname langci@comma.sft.change.lambada.hi\endcsname{\ensuremath{+0.0}}
\expandafter\def\csname langci@comma.sft.change.lambada.lo\endcsname{\ensuremath{-1.6}}
\expandafter\def\csname langci@comma.sft.change.lambada.q\endcsname{0.102}
\expandafter\def\csname langci@comma.sft.change.mmlu\endcsname{\ensuremath{-0.1}}
\expandafter\def\csname langci@comma.sft.change.mmlu.hi\endcsname{\ensuremath{+0.7}}
\expandafter\def\csname langci@comma.sft.change.mmlu.lo\endcsname{\ensuremath{-0.8}}
\expandafter\def\csname langci@comma.sft.change.mmlu.q\endcsname{0.984}
\expandafter\def\csname langci@comma.sft.change.obqa\endcsname{\ensuremath{+0.2}}
\expandafter\def\csname langci@comma.sft.change.obqa.hi\endcsname{\ensuremath{+2.0}}
\expandafter\def\csname langci@comma.sft.change.obqa.lo\endcsname{\ensuremath{-1.6}}
\expandafter\def\csname langci@comma.sft.change.obqa.q\endcsname{0.984}
\expandafter\def\csname langci@comma.sft.change.piqa\endcsname{\ensuremath{-0.3}}
\expandafter\def\csname langci@comma.sft.change.piqa.hi\endcsname{\ensuremath{+0.5}}
\expandafter\def\csname langci@comma.sft.change.piqa.lo\endcsname{\ensuremath{-1.2}}
\expandafter\def\csname langci@comma.sft.change.piqa.q\endcsname{0.722}
\expandafter\def\csname langci@comma.sft.change.winog\endcsname{\ensuremath{+0.5}}
\expandafter\def\csname langci@comma.sft.change.winog.hi\endcsname{\ensuremath{+2.2}}
\expandafter\def\csname langci@comma.sft.change.winog.lo\endcsname{\ensuremath{-1.3}}
\expandafter\def\csname langci@comma.sft.change.winog.q\endcsname{0.818}
\expandafter\def\csname langci@comma.sft.copa\endcsname{73.0}
\expandafter\def\csname langci@comma.sft.csqa\endcsname{20.6}
\expandafter\def\csname langci@comma.sft.hellas\endcsname{53.3}
\expandafter\def\csname langci@comma.sft.lambada\endcsname{56.4}
\expandafter\def\csname langci@comma.sft.mmlu\endcsname{26.7}
\expandafter\def\csname langci@comma.sft.obqa\endcsname{33.6}
\expandafter\def\csname langci@comma.sft.piqa\endcsname{71.5}
\expandafter\def\csname langci@comma.sft.winog\endcsname{61.3}
\expandafter\def\csname langci@fineweb.base.arc-c\endcsname{48.1}
\expandafter\def\csname langci@fineweb.base.arc-e\endcsname{78.8}
\expandafter\def\csname langci@fineweb.base.avg\endcsname{57.30}
\expandafter\def\csname langci@fineweb.base.boolq\endcsname{70.0}
\expandafter\def\csname langci@fineweb.base.change.arc-c\endcsname{\ensuremath{-0.3}}
\expandafter\def\csname langci@fineweb.base.change.arc-c.hi\endcsname{\ensuremath{+1.4}}
\expandafter\def\csname langci@fineweb.base.change.arc-c.lo\endcsname{\ensuremath{-2.0}}
\expandafter\def\csname langci@fineweb.base.change.arc-c.q\endcsname{0.982}
\expandafter\def\csname langci@fineweb.base.change.arc-e\endcsname{\ensuremath{+1.9}}
\expandafter\def\csname langci@fineweb.base.change.arc-e.hi\endcsname{\ensuremath{+3.0}}
\expandafter\def\csname langci@fineweb.base.change.arc-e.lo\endcsname{\ensuremath{+0.8}}
\expandafter\def\csname langci@fineweb.base.change.arc-e.q\endcsname{0.016}
\expandafter\def\csname langci@fineweb.base.change.avg\endcsname{\ensuremath{+0.55}}
\expandafter\def\csname langci@fineweb.base.change.avg.hi\endcsname{\ensuremath{+1.10}}
\expandafter\def\csname langci@fineweb.base.change.avg.lo\endcsname{\ensuremath{+0.00}}
\expandafter\def\csname langci@fineweb.base.change.avg.q\endcsname{0.097}
\expandafter\def\csname langci@fineweb.base.change.boolq\endcsname{\ensuremath{+5.1}}
\expandafter\def\csname langci@fineweb.base.change.boolq.hi\endcsname{\ensuremath{+6.5}}
\expandafter\def\csname langci@fineweb.base.change.boolq.lo\endcsname{\ensuremath{+3.7}}
\expandafter\def\csname langci@fineweb.base.change.boolq.q\endcsname{0.003}
\expandafter\def\csname langci@fineweb.base.change.copa\endcsname{\ensuremath{-1.0}}
\expandafter\def\csname langci@fineweb.base.change.copa.hi\endcsname{\ensuremath{+3.0}}
\expandafter\def\csname langci@fineweb.base.change.copa.lo\endcsname{\ensuremath{-5.0}}
\expandafter\def\csname langci@fineweb.base.change.copa.q\endcsname{1.000}
\expandafter\def\csname langci@fineweb.base.change.csqa\endcsname{\ensuremath{-0.2}}
\expandafter\def\csname langci@fineweb.base.change.csqa.hi\endcsname{\ensuremath{+1.1}}
\expandafter\def\csname langci@fineweb.base.change.csqa.lo\endcsname{\ensuremath{-1.6}}
\expandafter\def\csname langci@fineweb.base.change.csqa.q\endcsname{0.982}
\expandafter\def\csname langci@fineweb.base.change.hellas\endcsname{\ensuremath{-2.4}}
\expandafter\def\csname langci@fineweb.base.change.hellas.hi\endcsname{\ensuremath{-1.9}}
\expandafter\def\csname langci@fineweb.base.change.hellas.lo\endcsname{\ensuremath{-2.9}}
\expandafter\def\csname langci@fineweb.base.change.hellas.q\endcsname{0.003}
\expandafter\def\csname langci@fineweb.base.change.lambada\endcsname{\ensuremath{+1.9}}
\expandafter\def\csname langci@fineweb.base.change.lambada.hi\endcsname{\ensuremath{+2.7}}
\expandafter\def\csname langci@fineweb.base.change.lambada.lo\endcsname{\ensuremath{+1.0}}
\expandafter\def\csname langci@fineweb.base.change.lambada.q\endcsname{0.003}
\expandafter\def\csname langci@fineweb.base.change.mmlu\endcsname{\ensuremath{+0.7}}
\expandafter\def\csname langci@fineweb.base.change.mmlu.hi\endcsname{\ensuremath{+1.4}}
\expandafter\def\csname langci@fineweb.base.change.mmlu.lo\endcsname{\ensuremath{+0.0}}
\expandafter\def\csname langci@fineweb.base.change.mmlu.q\endcsname{0.157}
\expandafter\def\csname langci@fineweb.base.change.obqa\endcsname{\ensuremath{+0.4}}
\expandafter\def\csname langci@fineweb.base.change.obqa.hi\endcsname{\ensuremath{+2.8}}
\expandafter\def\csname langci@fineweb.base.change.obqa.lo\endcsname{\ensuremath{-1.8}}
\expandafter\def\csname langci@fineweb.base.change.obqa.q\endcsname{1.000}
\expandafter\def\csname langci@fineweb.base.change.piqa\endcsname{\ensuremath{-0.6}}
\expandafter\def\csname langci@fineweb.base.change.piqa.hi\endcsname{\ensuremath{+0.3}}
\expandafter\def\csname langci@fineweb.base.change.piqa.lo\endcsname{\ensuremath{-1.5}}
\expandafter\def\csname langci@fineweb.base.change.piqa.q\endcsname{0.532}
\expandafter\def\csname langci@fineweb.base.change.winog\endcsname{\ensuremath{+0.6}}
\expandafter\def\csname langci@fineweb.base.change.winog.hi\endcsname{\ensuremath{+2.4}}
\expandafter\def\csname langci@fineweb.base.change.winog.lo\endcsname{\ensuremath{-1.0}}
\expandafter\def\csname langci@fineweb.base.change.winog.q\endcsname{0.806}
\expandafter\def\csname langci@fineweb.base.copa\endcsname{81.0}
\expandafter\def\csname langci@fineweb.base.csqa\endcsname{20.9}
\expandafter\def\csname langci@fineweb.base.hellas\endcsname{64.7}
\expandafter\def\csname langci@fineweb.base.lambada\endcsname{57.5}
\expandafter\def\csname langci@fineweb.base.mmlu\endcsname{26.8}
\expandafter\def\csname langci@fineweb.base.obqa\endcsname{42.8}
\expandafter\def\csname langci@fineweb.base.piqa\endcsname{76.6}
\expandafter\def\csname langci@fineweb.base.winog\endcsname{63.1}
\expandafter\def\csname langci@fineweb.base4k.arc-c\endcsname{48.5}
\expandafter\def\csname langci@fineweb.base4k.arc-e\endcsname{76.9}
\expandafter\def\csname langci@fineweb.base4k.avg\endcsname{56.75}
\expandafter\def\csname langci@fineweb.base4k.boolq\endcsname{64.9}
\expandafter\def\csname langci@fineweb.base4k.copa\endcsname{82.0}
\expandafter\def\csname langci@fineweb.base4k.csqa\endcsname{21.1}
\expandafter\def\csname langci@fineweb.base4k.hellas\endcsname{67.1}
\expandafter\def\csname langci@fineweb.base4k.lambada\endcsname{55.7}
\expandafter\def\csname langci@fineweb.base4k.mmlu\endcsname{26.1}
\expandafter\def\csname langci@fineweb.base4k.obqa\endcsname{42.4}
\expandafter\def\csname langci@fineweb.base4k.piqa\endcsname{77.1}
\expandafter\def\csname langci@fineweb.base4k.winog\endcsname{62.4}
\expandafter\def\csname langci@fineweb.dpo.arc-c\endcsname{47.4}
\expandafter\def\csname langci@fineweb.dpo.arc-e\endcsname{78.1}
\expandafter\def\csname langci@fineweb.dpo.avg\endcsname{56.84}
\expandafter\def\csname langci@fineweb.dpo.boolq\endcsname{65.7}
\expandafter\def\csname langci@fineweb.dpo.change.arc-c\endcsname{\ensuremath{+0.3}}
\expandafter\def\csname langci@fineweb.dpo.change.arc-c.hi\endcsname{\ensuremath{+0.6}}
\expandafter\def\csname langci@fineweb.dpo.change.arc-c.lo\endcsname{\ensuremath{+0.0}}
\expandafter\def\csname langci@fineweb.dpo.change.arc-c.q\endcsname{0.307}
\expandafter\def\csname langci@fineweb.dpo.change.arc-e\endcsname{\ensuremath{+0.0}}
\expandafter\def\csname langci@fineweb.dpo.change.arc-e.hi\endcsname{\ensuremath{+0.2}}
\expandafter\def\csname langci@fineweb.dpo.change.arc-e.lo\endcsname{\ensuremath{-0.2}}
\expandafter\def\csname langci@fineweb.dpo.change.arc-e.q\endcsname{1.000}
\expandafter\def\csname langci@fineweb.dpo.change.avg\endcsname{\ensuremath{+0.06}}
\expandafter\def\csname langci@fineweb.dpo.change.avg.hi\endcsname{\ensuremath{+0.11}}
\expandafter\def\csname langci@fineweb.dpo.change.avg.lo\endcsname{\ensuremath{+0.01}}
\expandafter\def\csname langci@fineweb.dpo.change.avg.q\endcsname{0.070}
\expandafter\def\csname langci@fineweb.dpo.change.boolq\endcsname{\ensuremath{+0.1}}
\expandafter\def\csname langci@fineweb.dpo.change.boolq.hi\endcsname{\ensuremath{+0.2}}
\expandafter\def\csname langci@fineweb.dpo.change.boolq.lo\endcsname{\ensuremath{+0.0}}
\expandafter\def\csname langci@fineweb.dpo.change.boolq.q\endcsname{0.545}
\expandafter\def\csname langci@fineweb.dpo.change.copa\endcsname{\ensuremath{+0.0}}
\expandafter\def\csname langci@fineweb.dpo.change.copa.hi\endcsname{\ensuremath{+0.0}}
\expandafter\def\csname langci@fineweb.dpo.change.copa.lo\endcsname{\ensuremath{+0.0}}
\expandafter\def\csname langci@fineweb.dpo.change.copa.q\endcsname{1.000}
\expandafter\def\csname langci@fineweb.dpo.change.csqa\endcsname{\ensuremath{+0.0}}
\expandafter\def\csname langci@fineweb.dpo.change.csqa.hi\endcsname{\ensuremath{+0.0}}
\expandafter\def\csname langci@fineweb.dpo.change.csqa.lo\endcsname{\ensuremath{+0.0}}
\expandafter\def\csname langci@fineweb.dpo.change.csqa.q\endcsname{1.000}
\expandafter\def\csname langci@fineweb.dpo.change.hellas\endcsname{\ensuremath{+0.2}}
\expandafter\def\csname langci@fineweb.dpo.change.hellas.hi\endcsname{\ensuremath{+0.3}}
\expandafter\def\csname langci@fineweb.dpo.change.hellas.lo\endcsname{\ensuremath{+0.1}}
\expandafter\def\csname langci@fineweb.dpo.change.hellas.q\endcsname{0.003}
\expandafter\def\csname langci@fineweb.dpo.change.lambada\endcsname{\ensuremath{+0.3}}
\expandafter\def\csname langci@fineweb.dpo.change.lambada.hi\endcsname{\ensuremath{+0.4}}
\expandafter\def\csname langci@fineweb.dpo.change.lambada.lo\endcsname{\ensuremath{+0.1}}
\expandafter\def\csname langci@fineweb.dpo.change.lambada.q\endcsname{0.003}
\expandafter\def\csname langci@fineweb.dpo.change.mmlu\endcsname{\ensuremath{+0.0}}
\expandafter\def\csname langci@fineweb.dpo.change.mmlu.hi\endcsname{\ensuremath{+0.2}}
\expandafter\def\csname langci@fineweb.dpo.change.mmlu.lo\endcsname{\ensuremath{-0.1}}
\expandafter\def\csname langci@fineweb.dpo.change.mmlu.q\endcsname{0.907}
\expandafter\def\csname langci@fineweb.dpo.change.obqa\endcsname{\ensuremath{+0.0}}
\expandafter\def\csname langci@fineweb.dpo.change.obqa.hi\endcsname{\ensuremath{+0.0}}
\expandafter\def\csname langci@fineweb.dpo.change.obqa.lo\endcsname{\ensuremath{+0.0}}
\expandafter\def\csname langci@fineweb.dpo.change.obqa.q\endcsname{1.000}
\expandafter\def\csname langci@fineweb.dpo.change.piqa\endcsname{\ensuremath{-0.1}}
\expandafter\def\csname langci@fineweb.dpo.change.piqa.hi\endcsname{\ensuremath{+0.0}}
\expandafter\def\csname langci@fineweb.dpo.change.piqa.lo\endcsname{\ensuremath{-0.2}}
\expandafter\def\csname langci@fineweb.dpo.change.piqa.q\endcsname{0.982}
\expandafter\def\csname langci@fineweb.dpo.change.winog\endcsname{\ensuremath{-0.2}}
\expandafter\def\csname langci@fineweb.dpo.change.winog.hi\endcsname{\ensuremath{+0.2}}
\expandafter\def\csname langci@fineweb.dpo.change.winog.lo\endcsname{\ensuremath{-0.5}}
\expandafter\def\csname langci@fineweb.dpo.change.winog.q\endcsname{0.803}
\expandafter\def\csname langci@fineweb.dpo.copa\endcsname{81.0}
\expandafter\def\csname langci@fineweb.dpo.csqa\endcsname{20.6}
\expandafter\def\csname langci@fineweb.dpo.from-base.arc-c\endcsname{\ensuremath{-0.8}}
\expandafter\def\csname langci@fineweb.dpo.from-base.arc-c.hi\endcsname{\ensuremath{+0.7}}
\expandafter\def\csname langci@fineweb.dpo.from-base.arc-c.lo\endcsname{\ensuremath{-2.2}}
\expandafter\def\csname langci@fineweb.dpo.from-base.arc-c.q\endcsname{0.621}
\expandafter\def\csname langci@fineweb.dpo.from-base.arc-e\endcsname{\ensuremath{-0.7}}
\expandafter\def\csname langci@fineweb.dpo.from-base.arc-e.hi\endcsname{\ensuremath{+0.1}}
\expandafter\def\csname langci@fineweb.dpo.from-base.arc-e.lo\endcsname{\ensuremath{-1.5}}
\expandafter\def\csname langci@fineweb.dpo.from-base.arc-e.q\endcsname{0.307}
\expandafter\def\csname langci@fineweb.dpo.from-base.avg\endcsname{\ensuremath{-0.46}}
\expandafter\def\csname langci@fineweb.dpo.from-base.avg.hi\endcsname{\ensuremath{+0.09}}
\expandafter\def\csname langci@fineweb.dpo.from-base.avg.lo\endcsname{\ensuremath{-1.05}}
\expandafter\def\csname langci@fineweb.dpo.from-base.avg.q\endcsname{0.139}
\expandafter\def\csname langci@fineweb.dpo.from-base.boolq\endcsname{\ensuremath{-4.3}}
\expandafter\def\csname langci@fineweb.dpo.from-base.boolq.hi\endcsname{\ensuremath{-2.9}}
\expandafter\def\csname langci@fineweb.dpo.from-base.boolq.lo\endcsname{\ensuremath{-5.5}}
\expandafter\def\csname langci@fineweb.dpo.from-base.boolq.q\endcsname{0.003}
\expandafter\def\csname langci@fineweb.dpo.from-base.copa\endcsname{\ensuremath{+0.0}}
\expandafter\def\csname langci@fineweb.dpo.from-base.copa.hi\endcsname{\ensuremath{+5.0}}
\expandafter\def\csname langci@fineweb.dpo.from-base.copa.lo\endcsname{\ensuremath{-5.0}}
\expandafter\def\csname langci@fineweb.dpo.from-base.copa.q\endcsname{1.000}
\expandafter\def\csname langci@fineweb.dpo.from-base.csqa\endcsname{\ensuremath{-0.2}}
\expandafter\def\csname langci@fineweb.dpo.from-base.csqa.hi\endcsname{\ensuremath{+1.1}}
\expandafter\def\csname langci@fineweb.dpo.from-base.csqa.lo\endcsname{\ensuremath{-1.6}}
\expandafter\def\csname langci@fineweb.dpo.from-base.csqa.q\endcsname{0.982}
\expandafter\def\csname langci@fineweb.dpo.from-base.hellas\endcsname{\ensuremath{+2.3}}
\expandafter\def\csname langci@fineweb.dpo.from-base.hellas.hi\endcsname{\ensuremath{+2.8}}
\expandafter\def\csname langci@fineweb.dpo.from-base.hellas.lo\endcsname{\ensuremath{+1.9}}
\expandafter\def\csname langci@fineweb.dpo.from-base.hellas.q\endcsname{0.003}
\expandafter\def\csname langci@fineweb.dpo.from-base.lambada\endcsname{\ensuremath{-0.2}}
\expandafter\def\csname langci@fineweb.dpo.from-base.lambada.hi\endcsname{\ensuremath{+0.5}}
\expandafter\def\csname langci@fineweb.dpo.from-base.lambada.lo\endcsname{\ensuremath{-0.9}}
\expandafter\def\csname langci@fineweb.dpo.from-base.lambada.q\endcsname{0.907}
\expandafter\def\csname langci@fineweb.dpo.from-base.mmlu\endcsname{\ensuremath{-0.9}}
\expandafter\def\csname langci@fineweb.dpo.from-base.mmlu.hi\endcsname{\ensuremath{-0.2}}
\expandafter\def\csname langci@fineweb.dpo.from-base.mmlu.lo\endcsname{\ensuremath{-1.6}}
\expandafter\def\csname langci@fineweb.dpo.from-base.mmlu.q\endcsname{0.069}
\expandafter\def\csname langci@fineweb.dpo.from-base.obqa\endcsname{\ensuremath{-1.2}}
\expandafter\def\csname langci@fineweb.dpo.from-base.obqa.hi\endcsname{\ensuremath{+0.8}}
\expandafter\def\csname langci@fineweb.dpo.from-base.obqa.lo\endcsname{\ensuremath{-3.4}}
\expandafter\def\csname langci@fineweb.dpo.from-base.obqa.q\endcsname{0.621}
\expandafter\def\csname langci@fineweb.dpo.from-base.piqa\endcsname{\ensuremath{+1.0}}
\expandafter\def\csname langci@fineweb.dpo.from-base.piqa.hi\endcsname{\ensuremath{+1.9}}
\expandafter\def\csname langci@fineweb.dpo.from-base.piqa.lo\endcsname{\ensuremath{+0.1}}
\expandafter\def\csname langci@fineweb.dpo.from-base.piqa.q\endcsname{0.098}
\expandafter\def\csname langci@fineweb.dpo.from-base.winog\endcsname{\ensuremath{-0.2}}
\expandafter\def\csname langci@fineweb.dpo.from-base.winog.hi\endcsname{\ensuremath{+1.3}}
\expandafter\def\csname langci@fineweb.dpo.from-base.winog.lo\endcsname{\ensuremath{-1.7}}
\expandafter\def\csname langci@fineweb.dpo.from-base.winog.q\endcsname{1.000}
\expandafter\def\csname langci@fineweb.dpo.hellas\endcsname{67.0}
\expandafter\def\csname langci@fineweb.dpo.lambada\endcsname{57.3}
\expandafter\def\csname langci@fineweb.dpo.mmlu\endcsname{26.0}
\expandafter\def\csname langci@fineweb.dpo.obqa\endcsname{41.6}
\expandafter\def\csname langci@fineweb.dpo.piqa\endcsname{77.6}
\expandafter\def\csname langci@fineweb.dpo.winog\endcsname{62.9}
\expandafter\def\csname langci@fineweb.dpo4k.arc-c\endcsname{48.4}
\expandafter\def\csname langci@fineweb.dpo4k.arc-e\endcsname{78.5}
\expandafter\def\csname langci@fineweb.dpo4k.avg\endcsname{57.46}
\expandafter\def\csname langci@fineweb.dpo4k.boolq\endcsname{65.9}
\expandafter\def\csname langci@fineweb.dpo4k.change.arc-c\endcsname{\ensuremath{+0.3}}
\expandafter\def\csname langci@fineweb.dpo4k.change.arc-c.hi\endcsname{\ensuremath{+0.6}}
\expandafter\def\csname langci@fineweb.dpo4k.change.arc-c.lo\endcsname{\ensuremath{+0.0}}
\expandafter\def\csname langci@fineweb.dpo4k.change.arc-c.q\endcsname{0.307}
\expandafter\def\csname langci@fineweb.dpo4k.change.arc-e\endcsname{\ensuremath{+0.0}}
\expandafter\def\csname langci@fineweb.dpo4k.change.arc-e.hi\endcsname{\ensuremath{+0.1}}
\expandafter\def\csname langci@fineweb.dpo4k.change.arc-e.lo\endcsname{\ensuremath{-0.2}}
\expandafter\def\csname langci@fineweb.dpo4k.change.arc-e.q\endcsname{0.986}
\expandafter\def\csname langci@fineweb.dpo4k.change.avg\endcsname{\ensuremath{+0.09}}
\expandafter\def\csname langci@fineweb.dpo4k.change.avg.hi\endcsname{\ensuremath{+0.15}}
\expandafter\def\csname langci@fineweb.dpo4k.change.avg.lo\endcsname{\ensuremath{+0.03}}
\expandafter\def\csname langci@fineweb.dpo4k.change.avg.q\endcsname{0.012}
\expandafter\def\csname langci@fineweb.dpo4k.change.boolq\endcsname{\ensuremath{+0.0}}
\expandafter\def\csname langci@fineweb.dpo4k.change.boolq.hi\endcsname{\ensuremath{+0.2}}
\expandafter\def\csname langci@fineweb.dpo4k.change.boolq.lo\endcsname{\ensuremath{-0.2}}
\expandafter\def\csname langci@fineweb.dpo4k.change.boolq.q\endcsname{1.000}
\expandafter\def\csname langci@fineweb.dpo4k.change.copa\endcsname{\ensuremath{+0.0}}
\expandafter\def\csname langci@fineweb.dpo4k.change.copa.hi\endcsname{\ensuremath{+0.0}}
\expandafter\def\csname langci@fineweb.dpo4k.change.copa.lo\endcsname{\ensuremath{+0.0}}
\expandafter\def\csname langci@fineweb.dpo4k.change.copa.q\endcsname{1.000}
\expandafter\def\csname langci@fineweb.dpo4k.change.csqa\endcsname{\ensuremath{+0.0}}
\expandafter\def\csname langci@fineweb.dpo4k.change.csqa.hi\endcsname{\ensuremath{+0.2}}
\expandafter\def\csname langci@fineweb.dpo4k.change.csqa.lo\endcsname{\ensuremath{-0.2}}
\expandafter\def\csname langci@fineweb.dpo4k.change.csqa.q\endcsname{1.000}
\expandafter\def\csname langci@fineweb.dpo4k.change.hellas\endcsname{\ensuremath{+0.2}}
\expandafter\def\csname langci@fineweb.dpo4k.change.hellas.hi\endcsname{\ensuremath{+0.3}}
\expandafter\def\csname langci@fineweb.dpo4k.change.hellas.lo\endcsname{\ensuremath{+0.1}}
\expandafter\def\csname langci@fineweb.dpo4k.change.hellas.q\endcsname{0.003}
\expandafter\def\csname langci@fineweb.dpo4k.change.lambada\endcsname{\ensuremath{+0.1}}
\expandafter\def\csname langci@fineweb.dpo4k.change.lambada.hi\endcsname{\ensuremath{+0.3}}
\expandafter\def\csname langci@fineweb.dpo4k.change.lambada.lo\endcsname{\ensuremath{+0.0}}
\expandafter\def\csname langci@fineweb.dpo4k.change.lambada.q\endcsname{0.511}
\expandafter\def\csname langci@fineweb.dpo4k.change.mmlu\endcsname{\ensuremath{+0.0}}
\expandafter\def\csname langci@fineweb.dpo4k.change.mmlu.hi\endcsname{\ensuremath{+0.1}}
\expandafter\def\csname langci@fineweb.dpo4k.change.mmlu.lo\endcsname{\ensuremath{-0.2}}
\expandafter\def\csname langci@fineweb.dpo4k.change.mmlu.q\endcsname{0.907}
\expandafter\def\csname langci@fineweb.dpo4k.change.obqa\endcsname{\ensuremath{+0.2}}
\expandafter\def\csname langci@fineweb.dpo4k.change.obqa.hi\endcsname{\ensuremath{+0.6}}
\expandafter\def\csname langci@fineweb.dpo4k.change.obqa.lo\endcsname{\ensuremath{+0.0}}
\expandafter\def\csname langci@fineweb.dpo4k.change.obqa.q\endcsname{0.982}
\expandafter\def\csname langci@fineweb.dpo4k.change.piqa\endcsname{\ensuremath{+0.1}}
\expandafter\def\csname langci@fineweb.dpo4k.change.piqa.hi\endcsname{\ensuremath{+0.3}}
\expandafter\def\csname langci@fineweb.dpo4k.change.piqa.lo\endcsname{\ensuremath{+0.0}}
\expandafter\def\csname langci@fineweb.dpo4k.change.piqa.q\endcsname{0.600}
\expandafter\def\csname langci@fineweb.dpo4k.change.winog\endcsname{\ensuremath{+0.2}}
\expandafter\def\csname langci@fineweb.dpo4k.change.winog.hi\endcsname{\ensuremath{+0.4}}
\expandafter\def\csname langci@fineweb.dpo4k.change.winog.lo\endcsname{\ensuremath{+0.0}}
\expandafter\def\csname langci@fineweb.dpo4k.change.winog.q\endcsname{0.590}
\expandafter\def\csname langci@fineweb.dpo4k.copa\endcsname{83.0}
\expandafter\def\csname langci@fineweb.dpo4k.csqa\endcsname{19.7}
\expandafter\def\csname langci@fineweb.dpo4k.hellas\endcsname{67.8}
\expandafter\def\csname langci@fineweb.dpo4k.lambada\endcsname{59.3}
\expandafter\def\csname langci@fineweb.dpo4k.mmlu\endcsname{26.9}
\expandafter\def\csname langci@fineweb.dpo4k.obqa\endcsname{42.0}
\expandafter\def\csname langci@fineweb.dpo4k.piqa\endcsname{77.1}
\expandafter\def\csname langci@fineweb.dpo4k.winog\endcsname{63.4}
\expandafter\def\csname langci@fineweb.sft-ot3.arc-c\endcsname{47.4}
\expandafter\def\csname langci@fineweb.sft-ot3.arc-e\endcsname{78.5}
\expandafter\def\csname langci@fineweb.sft-ot3.avg\endcsname{57.12}
\expandafter\def\csname langci@fineweb.sft-ot3.boolq\endcsname{69.5}
\expandafter\def\csname langci@fineweb.sft-ot3.change.arc-c\endcsname{\ensuremath{+0.3}}
\expandafter\def\csname langci@fineweb.sft-ot3.change.arc-c.hi\endcsname{\ensuremath{+1.7}}
\expandafter\def\csname langci@fineweb.sft-ot3.change.arc-c.lo\endcsname{\ensuremath{-1.2}}
\expandafter\def\csname langci@fineweb.sft-ot3.change.arc-c.q\endcsname{0.986}
\expandafter\def\csname langci@fineweb.sft-ot3.change.arc-e\endcsname{\ensuremath{+0.4}}
\expandafter\def\csname langci@fineweb.sft-ot3.change.arc-e.hi\endcsname{\ensuremath{+1.2}}
\expandafter\def\csname langci@fineweb.sft-ot3.change.arc-e.lo\endcsname{\ensuremath{-0.3}}
\expandafter\def\csname langci@fineweb.sft-ot3.change.arc-e.q\endcsname{0.621}
\expandafter\def\csname langci@fineweb.sft-ot3.change.avg\endcsname{\ensuremath{+0.34}}
\expandafter\def\csname langci@fineweb.sft-ot3.change.avg.hi\endcsname{\ensuremath{+0.81}}
\expandafter\def\csname langci@fineweb.sft-ot3.change.avg.lo\endcsname{\ensuremath{-0.13}}
\expandafter\def\csname langci@fineweb.sft-ot3.change.avg.q\endcsname{0.164}
\expandafter\def\csname langci@fineweb.sft-ot3.change.boolq\endcsname{\ensuremath{+3.9}}
\expandafter\def\csname langci@fineweb.sft-ot3.change.boolq.hi\endcsname{\ensuremath{+5.2}}
\expandafter\def\csname langci@fineweb.sft-ot3.change.boolq.lo\endcsname{\ensuremath{+2.6}}
\expandafter\def\csname langci@fineweb.sft-ot3.change.boolq.q\endcsname{0.003}
\expandafter\def\csname langci@fineweb.sft-ot3.change.copa\endcsname{\ensuremath{+2.0}}
\expandafter\def\csname langci@fineweb.sft-ot3.change.copa.hi\endcsname{\ensuremath{+6.0}}
\expandafter\def\csname langci@fineweb.sft-ot3.change.copa.lo\endcsname{\ensuremath{-2.0}}
\expandafter\def\csname langci@fineweb.sft-ot3.change.copa.q\endcsname{0.727}
\expandafter\def\csname langci@fineweb.sft-ot3.change.csqa\endcsname{\ensuremath{+0.7}}
\expandafter\def\csname langci@fineweb.sft-ot3.change.csqa.hi\endcsname{\ensuremath{+2.2}}
\expandafter\def\csname langci@fineweb.sft-ot3.change.csqa.lo\endcsname{\ensuremath{-0.7}}
\expandafter\def\csname langci@fineweb.sft-ot3.change.csqa.q\endcsname{0.649}
\expandafter\def\csname langci@fineweb.sft-ot3.change.hellas\endcsname{\ensuremath{-0.1}}
\expandafter\def\csname langci@fineweb.sft-ot3.change.hellas.hi\endcsname{\ensuremath{+0.3}}
\expandafter\def\csname langci@fineweb.sft-ot3.change.hellas.lo\endcsname{\ensuremath{-0.5}}
\expandafter\def\csname langci@fineweb.sft-ot3.change.hellas.q\endcsname{0.907}
\expandafter\def\csname langci@fineweb.sft-ot3.change.lambada\endcsname{\ensuremath{-3.1}}
\expandafter\def\csname langci@fineweb.sft-ot3.change.lambada.hi\endcsname{\ensuremath{-2.4}}
\expandafter\def\csname langci@fineweb.sft-ot3.change.lambada.lo\endcsname{\ensuremath{-3.9}}
\expandafter\def\csname langci@fineweb.sft-ot3.change.lambada.q\endcsname{0.003}
\expandafter\def\csname langci@fineweb.sft-ot3.change.mmlu\endcsname{\ensuremath{+0.8}}
\expandafter\def\csname langci@fineweb.sft-ot3.change.mmlu.hi\endcsname{\ensuremath{+1.6}}
\expandafter\def\csname langci@fineweb.sft-ot3.change.mmlu.lo\endcsname{\ensuremath{+0.1}}
\expandafter\def\csname langci@fineweb.sft-ot3.change.mmlu.q\endcsname{0.116}
\expandafter\def\csname langci@fineweb.sft-ot3.change.obqa\endcsname{\ensuremath{-0.8}}
\expandafter\def\csname langci@fineweb.sft-ot3.change.obqa.hi\endcsname{\ensuremath{+0.8}}
\expandafter\def\csname langci@fineweb.sft-ot3.change.obqa.lo\endcsname{\ensuremath{-2.4}}
\expandafter\def\csname langci@fineweb.sft-ot3.change.obqa.q\endcsname{0.723}
\expandafter\def\csname langci@fineweb.sft-ot3.change.piqa\endcsname{\ensuremath{-0.5}}
\expandafter\def\csname langci@fineweb.sft-ot3.change.piqa.hi\endcsname{\ensuremath{+0.3}}
\expandafter\def\csname langci@fineweb.sft-ot3.change.piqa.lo\endcsname{\ensuremath{-1.4}}
\expandafter\def\csname langci@fineweb.sft-ot3.change.piqa.q\endcsname{0.529}
\expandafter\def\csname langci@fineweb.sft-ot3.change.winog\endcsname{\ensuremath{+0.2}}
\expandafter\def\csname langci@fineweb.sft-ot3.change.winog.hi\endcsname{\ensuremath{+1.6}}
\expandafter\def\csname langci@fineweb.sft-ot3.change.winog.lo\endcsname{\ensuremath{-1.3}}
\expandafter\def\csname langci@fineweb.sft-ot3.change.winog.q\endcsname{1.000}
\expandafter\def\csname langci@fineweb.sft-ot3.copa\endcsname{83.0}
\expandafter\def\csname langci@fineweb.sft-ot3.csqa\endcsname{21.4}
\expandafter\def\csname langci@fineweb.sft-ot3.from-base.arc-c\endcsname{\ensuremath{-0.8}}
\expandafter\def\csname langci@fineweb.sft-ot3.from-base.arc-c.hi\endcsname{\ensuremath{+0.9}}
\expandafter\def\csname langci@fineweb.sft-ot3.from-base.arc-c.lo\endcsname{\ensuremath{-2.6}}
\expandafter\def\csname langci@fineweb.sft-ot3.from-base.arc-c.q\endcsname{0.726}
\expandafter\def\csname langci@fineweb.sft-ot3.from-base.arc-e\endcsname{\ensuremath{-0.3}}
\expandafter\def\csname langci@fineweb.sft-ot3.from-base.arc-e.hi\endcsname{\ensuremath{+0.7}}
\expandafter\def\csname langci@fineweb.sft-ot3.from-base.arc-e.lo\endcsname{\ensuremath{-1.3}}
\expandafter\def\csname langci@fineweb.sft-ot3.from-base.arc-e.q\endcsname{0.907}
\expandafter\def\csname langci@fineweb.sft-ot3.from-base.avg\endcsname{\ensuremath{-0.18}}
\expandafter\def\csname langci@fineweb.sft-ot3.from-base.avg.hi\endcsname{\ensuremath{+0.46}}
\expandafter\def\csname langci@fineweb.sft-ot3.from-base.avg.lo\endcsname{\ensuremath{-0.80}}
\expandafter\def\csname langci@fineweb.sft-ot3.from-base.avg.q\endcsname{0.567}
\expandafter\def\csname langci@fineweb.sft-ot3.from-base.boolq\endcsname{\ensuremath{-0.5}}
\expandafter\def\csname langci@fineweb.sft-ot3.from-base.boolq.hi\endcsname{\ensuremath{+0.6}}
\expandafter\def\csname langci@fineweb.sft-ot3.from-base.boolq.lo\endcsname{\ensuremath{-1.5}}
\expandafter\def\csname langci@fineweb.sft-ot3.from-base.boolq.q\endcsname{0.726}
\expandafter\def\csname langci@fineweb.sft-ot3.from-base.copa\endcsname{\ensuremath{+2.0}}
\expandafter\def\csname langci@fineweb.sft-ot3.from-base.copa.hi\endcsname{\ensuremath{+8.0}}
\expandafter\def\csname langci@fineweb.sft-ot3.from-base.copa.lo\endcsname{\ensuremath{-4.0}}
\expandafter\def\csname langci@fineweb.sft-ot3.from-base.copa.q\endcsname{0.907}
\expandafter\def\csname langci@fineweb.sft-ot3.from-base.csqa\endcsname{\ensuremath{+0.5}}
\expandafter\def\csname langci@fineweb.sft-ot3.from-base.csqa.hi\endcsname{\ensuremath{+2.2}}
\expandafter\def\csname langci@fineweb.sft-ot3.from-base.csqa.lo\endcsname{\ensuremath{-1.1}}
\expandafter\def\csname langci@fineweb.sft-ot3.from-base.csqa.q\endcsname{0.907}
\expandafter\def\csname langci@fineweb.sft-ot3.from-base.hellas\endcsname{\ensuremath{+2.0}}
\expandafter\def\csname langci@fineweb.sft-ot3.from-base.hellas.hi\endcsname{\ensuremath{+2.5}}
\expandafter\def\csname langci@fineweb.sft-ot3.from-base.hellas.lo\endcsname{\ensuremath{+1.5}}
\expandafter\def\csname langci@fineweb.sft-ot3.from-base.hellas.q\endcsname{0.003}
\expandafter\def\csname langci@fineweb.sft-ot3.from-base.lambada\endcsname{\ensuremath{-3.6}}
\expandafter\def\csname langci@fineweb.sft-ot3.from-base.lambada.hi\endcsname{\ensuremath{-2.7}}
\expandafter\def\csname langci@fineweb.sft-ot3.from-base.lambada.lo\endcsname{\ensuremath{-4.4}}
\expandafter\def\csname langci@fineweb.sft-ot3.from-base.lambada.q\endcsname{0.003}
\expandafter\def\csname langci@fineweb.sft-ot3.from-base.mmlu\endcsname{\ensuremath{-0.1}}
\expandafter\def\csname langci@fineweb.sft-ot3.from-base.mmlu.hi\endcsname{\ensuremath{+0.8}}
\expandafter\def\csname langci@fineweb.sft-ot3.from-base.mmlu.lo\endcsname{\ensuremath{-0.9}}
\expandafter\def\csname langci@fineweb.sft-ot3.from-base.mmlu.q\endcsname{1.000}
\expandafter\def\csname langci@fineweb.sft-ot3.from-base.obqa\endcsname{\ensuremath{-2.0}}
\expandafter\def\csname langci@fineweb.sft-ot3.from-base.obqa.hi\endcsname{\ensuremath{+0.2}}
\expandafter\def\csname langci@fineweb.sft-ot3.from-base.obqa.lo\endcsname{\ensuremath{-4.4}}
\expandafter\def\csname langci@fineweb.sft-ot3.from-base.obqa.q\endcsname{0.307}
\expandafter\def\csname langci@fineweb.sft-ot3.from-base.piqa\endcsname{\ensuremath{+0.5}}
\expandafter\def\csname langci@fineweb.sft-ot3.from-base.piqa.hi\endcsname{\ensuremath{+1.5}}
\expandafter\def\csname langci@fineweb.sft-ot3.from-base.piqa.lo\endcsname{\ensuremath{-0.5}}
\expandafter\def\csname langci@fineweb.sft-ot3.from-base.piqa.q\endcsname{0.621}
\expandafter\def\csname langci@fineweb.sft-ot3.from-base.winog\endcsname{\ensuremath{+0.2}}
\expandafter\def\csname langci@fineweb.sft-ot3.from-base.winog.hi\endcsname{\ensuremath{+1.9}}
\expandafter\def\csname langci@fineweb.sft-ot3.from-base.winog.lo\endcsname{\ensuremath{-1.5}}
\expandafter\def\csname langci@fineweb.sft-ot3.from-base.winog.q\endcsname{1.000}
\expandafter\def\csname langci@fineweb.sft-ot3.hellas\endcsname{66.7}
\expandafter\def\csname langci@fineweb.sft-ot3.lambada\endcsname{54.0}
\expandafter\def\csname langci@fineweb.sft-ot3.mmlu\endcsname{26.8}
\expandafter\def\csname langci@fineweb.sft-ot3.obqa\endcsname{40.8}
\expandafter\def\csname langci@fineweb.sft-ot3.piqa\endcsname{77.1}
\expandafter\def\csname langci@fineweb.sft-ot3.winog\endcsname{63.2}
\expandafter\def\csname langci@fineweb.sft.arc-c\endcsname{47.1}
\expandafter\def\csname langci@fineweb.sft.arc-e\endcsname{78.1}
\expandafter\def\csname langci@fineweb.sft.avg\endcsname{56.78}
\expandafter\def\csname langci@fineweb.sft.boolq\endcsname{65.7}
\expandafter\def\csname langci@fineweb.sft.change.arc-c\endcsname{\ensuremath{-1.0}}
\expandafter\def\csname langci@fineweb.sft.change.arc-c.hi\endcsname{\ensuremath{+0.4}}
\expandafter\def\csname langci@fineweb.sft.change.arc-c.lo\endcsname{\ensuremath{-2.5}}
\expandafter\def\csname langci@fineweb.sft.change.arc-c.q\endcsname{0.469}
\expandafter\def\csname langci@fineweb.sft.change.arc-e\endcsname{\ensuremath{-0.7}}
\expandafter\def\csname langci@fineweb.sft.change.arc-e.hi\endcsname{\ensuremath{+0.1}}
\expandafter\def\csname langci@fineweb.sft.change.arc-e.lo\endcsname{\ensuremath{-1.5}}
\expandafter\def\csname langci@fineweb.sft.change.arc-e.q\endcsname{0.311}
\expandafter\def\csname langci@fineweb.sft.change.avg\endcsname{\ensuremath{-0.52}}
\expandafter\def\csname langci@fineweb.sft.change.avg.hi\endcsname{\ensuremath{+0.04}}
\expandafter\def\csname langci@fineweb.sft.change.avg.lo\endcsname{\ensuremath{-1.11}}
\expandafter\def\csname langci@fineweb.sft.change.avg.q\endcsname{0.105}
\expandafter\def\csname langci@fineweb.sft.change.boolq\endcsname{\ensuremath{-4.3}}
\expandafter\def\csname langci@fineweb.sft.change.boolq.hi\endcsname{\ensuremath{-3.0}}
\expandafter\def\csname langci@fineweb.sft.change.boolq.lo\endcsname{\ensuremath{-5.6}}
\expandafter\def\csname langci@fineweb.sft.change.boolq.q\endcsname{0.003}
\expandafter\def\csname langci@fineweb.sft.change.copa\endcsname{\ensuremath{+0.0}}
\expandafter\def\csname langci@fineweb.sft.change.copa.hi\endcsname{\ensuremath{+5.0}}
\expandafter\def\csname langci@fineweb.sft.change.copa.lo\endcsname{\ensuremath{-5.0}}
\expandafter\def\csname langci@fineweb.sft.change.copa.q\endcsname{1.000}
\expandafter\def\csname langci@fineweb.sft.change.csqa\endcsname{\ensuremath{-0.2}}
\expandafter\def\csname langci@fineweb.sft.change.csqa.hi\endcsname{\ensuremath{+1.1}}
\expandafter\def\csname langci@fineweb.sft.change.csqa.lo\endcsname{\ensuremath{-1.6}}
\expandafter\def\csname langci@fineweb.sft.change.csqa.q\endcsname{0.982}
\expandafter\def\csname langci@fineweb.sft.change.hellas\endcsname{\ensuremath{+2.1}}
\expandafter\def\csname langci@fineweb.sft.change.hellas.hi\endcsname{\ensuremath{+2.6}}
\expandafter\def\csname langci@fineweb.sft.change.hellas.lo\endcsname{\ensuremath{+1.7}}
\expandafter\def\csname langci@fineweb.sft.change.hellas.q\endcsname{0.003}
\expandafter\def\csname langci@fineweb.sft.change.lambada\endcsname{\ensuremath{-0.4}}
\expandafter\def\csname langci@fineweb.sft.change.lambada.hi\endcsname{\ensuremath{+0.2}}
\expandafter\def\csname langci@fineweb.sft.change.lambada.lo\endcsname{\ensuremath{-1.1}}
\expandafter\def\csname langci@fineweb.sft.change.lambada.q\endcsname{0.529}
\expandafter\def\csname langci@fineweb.sft.change.mmlu\endcsname{\ensuremath{-0.9}}
\expandafter\def\csname langci@fineweb.sft.change.mmlu.hi\endcsname{\ensuremath{-0.2}}
\expandafter\def\csname langci@fineweb.sft.change.mmlu.lo\endcsname{\ensuremath{-1.6}}
\expandafter\def\csname langci@fineweb.sft.change.mmlu.q\endcsname{0.042}
\expandafter\def\csname langci@fineweb.sft.change.obqa\endcsname{\ensuremath{-1.2}}
\expandafter\def\csname langci@fineweb.sft.change.obqa.hi\endcsname{\ensuremath{+0.8}}
\expandafter\def\csname langci@fineweb.sft.change.obqa.lo\endcsname{\ensuremath{-3.4}}
\expandafter\def\csname langci@fineweb.sft.change.obqa.q\endcsname{0.621}
\expandafter\def\csname langci@fineweb.sft.change.piqa\endcsname{\ensuremath{+1.1}}
\expandafter\def\csname langci@fineweb.sft.change.piqa.hi\endcsname{\ensuremath{+2.0}}
\expandafter\def\csname langci@fineweb.sft.change.piqa.lo\endcsname{\ensuremath{+0.2}}
\expandafter\def\csname langci@fineweb.sft.change.piqa.q\endcsname{0.082}
\expandafter\def\csname langci@fineweb.sft.change.winog\endcsname{\ensuremath{+0.0}}
\expandafter\def\csname langci@fineweb.sft.change.winog.hi\endcsname{\ensuremath{+1.5}}
\expandafter\def\csname langci@fineweb.sft.change.winog.lo\endcsname{\ensuremath{-1.6}}
\expandafter\def\csname langci@fineweb.sft.change.winog.q\endcsname{1.000}
\expandafter\def\csname langci@fineweb.sft.copa\endcsname{81.0}
\expandafter\def\csname langci@fineweb.sft.csqa\endcsname{20.6}
\expandafter\def\csname langci@fineweb.sft.hellas\endcsname{66.8}
\expandafter\def\csname langci@fineweb.sft.lambada\endcsname{57.1}
\expandafter\def\csname langci@fineweb.sft.mmlu\endcsname{25.9}
\expandafter\def\csname langci@fineweb.sft.obqa\endcsname{41.6}
\expandafter\def\csname langci@fineweb.sft.piqa\endcsname{77.6}
\expandafter\def\csname langci@fineweb.sft.winog\endcsname{63.1}
\expandafter\def\csname langci@fineweb.sft4k.arc-c\endcsname{48.1}
\expandafter\def\csname langci@fineweb.sft4k.arc-e\endcsname{78.5}
\expandafter\def\csname langci@fineweb.sft4k.avg\endcsname{57.37}
\expandafter\def\csname langci@fineweb.sft4k.boolq\endcsname{65.9}
\expandafter\def\csname langci@fineweb.sft4k.change.arc-c\endcsname{\ensuremath{-0.3}}
\expandafter\def\csname langci@fineweb.sft4k.change.arc-c.hi\endcsname{\ensuremath{+1.2}}
\expandafter\def\csname langci@fineweb.sft4k.change.arc-c.lo\endcsname{\ensuremath{-2.0}}
\expandafter\def\csname langci@fineweb.sft4k.change.arc-c.q\endcsname{0.982}
\expandafter\def\csname langci@fineweb.sft4k.change.arc-e\endcsname{\ensuremath{+1.6}}
\expandafter\def\csname langci@fineweb.sft4k.change.arc-e.hi\endcsname{\ensuremath{+2.7}}
\expandafter\def\csname langci@fineweb.sft4k.change.arc-e.lo\endcsname{\ensuremath{+0.6}}
\expandafter\def\csname langci@fineweb.sft4k.change.arc-e.q\endcsname{0.013}
\expandafter\def\csname langci@fineweb.sft4k.change.avg\endcsname{\ensuremath{+0.62}}
\expandafter\def\csname langci@fineweb.sft4k.change.avg.hi\endcsname{\ensuremath{+1.15}}
\expandafter\def\csname langci@fineweb.sft4k.change.avg.lo\endcsname{\ensuremath{+0.07}}
\expandafter\def\csname langci@fineweb.sft4k.change.avg.q\endcsname{0.081}
\expandafter\def\csname langci@fineweb.sft4k.change.boolq\endcsname{\ensuremath{+1.0}}
\expandafter\def\csname langci@fineweb.sft4k.change.boolq.hi\endcsname{\ensuremath{+1.8}}
\expandafter\def\csname langci@fineweb.sft4k.change.boolq.lo\endcsname{\ensuremath{+0.3}}
\expandafter\def\csname langci@fineweb.sft4k.change.boolq.q\endcsname{0.016}
\expandafter\def\csname langci@fineweb.sft4k.change.copa\endcsname{\ensuremath{+1.0}}
\expandafter\def\csname langci@fineweb.sft4k.change.copa.hi\endcsname{\ensuremath{+5.0}}
\expandafter\def\csname langci@fineweb.sft4k.change.copa.lo\endcsname{\ensuremath{-4.0}}
\expandafter\def\csname langci@fineweb.sft4k.change.copa.q\endcsname{1.000}
\expandafter\def\csname langci@fineweb.sft4k.change.csqa\endcsname{\ensuremath{-1.5}}
\expandafter\def\csname langci@fineweb.sft4k.change.csqa.hi\endcsname{\ensuremath{+0.7}}
\expandafter\def\csname langci@fineweb.sft4k.change.csqa.lo\endcsname{\ensuremath{-3.7}}
\expandafter\def\csname langci@fineweb.sft4k.change.csqa.q\endcsname{0.529}
\expandafter\def\csname langci@fineweb.sft4k.change.hellas\endcsname{\ensuremath{+0.5}}
\expandafter\def\csname langci@fineweb.sft4k.change.hellas.hi\endcsname{\ensuremath{+0.8}}
\expandafter\def\csname langci@fineweb.sft4k.change.hellas.lo\endcsname{\ensuremath{+0.2}}
\expandafter\def\csname langci@fineweb.sft4k.change.hellas.q\endcsname{0.013}
\expandafter\def\csname langci@fineweb.sft4k.change.lambada\endcsname{\ensuremath{+3.6}}
\expandafter\def\csname langci@fineweb.sft4k.change.lambada.hi\endcsname{\ensuremath{+4.3}}
\expandafter\def\csname langci@fineweb.sft4k.change.lambada.lo\endcsname{\ensuremath{+2.8}}
\expandafter\def\csname langci@fineweb.sft4k.change.lambada.q\endcsname{0.003}
\expandafter\def\csname langci@fineweb.sft4k.change.mmlu\endcsname{\ensuremath{+0.9}}
\expandafter\def\csname langci@fineweb.sft4k.change.mmlu.hi\endcsname{\ensuremath{+1.6}}
\expandafter\def\csname langci@fineweb.sft4k.change.mmlu.lo\endcsname{\ensuremath{+0.0}}
\expandafter\def\csname langci@fineweb.sft4k.change.mmlu.q\endcsname{0.150}
\expandafter\def\csname langci@fineweb.sft4k.change.obqa\endcsname{\ensuremath{-0.6}}
\expandafter\def\csname langci@fineweb.sft4k.change.obqa.hi\endcsname{\ensuremath{+1.2}}
\expandafter\def\csname langci@fineweb.sft4k.change.obqa.lo\endcsname{\ensuremath{-2.4}}
\expandafter\def\csname langci@fineweb.sft4k.change.obqa.q\endcsname{0.907}
\expandafter\def\csname langci@fineweb.sft4k.change.piqa\endcsname{\ensuremath{-0.1}}
\expandafter\def\csname langci@fineweb.sft4k.change.piqa.hi\endcsname{\ensuremath{+0.7}}
\expandafter\def\csname langci@fineweb.sft4k.change.piqa.lo\endcsname{\ensuremath{-0.9}}
\expandafter\def\csname langci@fineweb.sft4k.change.piqa.q\endcsname{1.000}
\expandafter\def\csname langci@fineweb.sft4k.change.winog\endcsname{\ensuremath{+0.8}}
\expandafter\def\csname langci@fineweb.sft4k.change.winog.hi\endcsname{\ensuremath{+2.4}}
\expandafter\def\csname langci@fineweb.sft4k.change.winog.lo\endcsname{\ensuremath{-0.9}}
\expandafter\def\csname langci@fineweb.sft4k.change.winog.q\endcsname{0.649}
\expandafter\def\csname langci@fineweb.sft4k.copa\endcsname{83.0}
\expandafter\def\csname langci@fineweb.sft4k.csqa\endcsname{19.7}
\expandafter\def\csname langci@fineweb.sft4k.hellas\endcsname{67.6}
\expandafter\def\csname langci@fineweb.sft4k.lambada\endcsname{59.2}
\expandafter\def\csname langci@fineweb.sft4k.mmlu\endcsname{27.0}
\expandafter\def\csname langci@fineweb.sft4k.obqa\endcsname{41.8}
\expandafter\def\csname langci@fineweb.sft4k.piqa\endcsname{77.0}
\expandafter\def\csname langci@fineweb.sft4k.winog\endcsname{63.2}
\expandafter\def\csname langci@mv.base.arc-c\endcsname{41.6}
\expandafter\def\csname langci@mv.base.arc-e\endcsname{71.4}
\expandafter\def\csname langci@mv.base.avg\endcsname{54.96}
\expandafter\def\csname langci@mv.base.boolq\endcsname{72.6}
\expandafter\def\csname langci@mv.base.change.arc-c\endcsname{\ensuremath{+1.4}}
\expandafter\def\csname langci@mv.base.change.arc-c.hi\endcsname{\ensuremath{+2.9}}
\expandafter\def\csname langci@mv.base.change.arc-c.lo\endcsname{\ensuremath{-0.1}}
\expandafter\def\csname langci@mv.base.change.arc-c.q\endcsname{0.197}
\expandafter\def\csname langci@mv.base.change.arc-e\endcsname{\ensuremath{+0.5}}
\expandafter\def\csname langci@mv.base.change.arc-e.hi\endcsname{\ensuremath{+1.4}}
\expandafter\def\csname langci@mv.base.change.arc-e.lo\endcsname{\ensuremath{-0.4}}
\expandafter\def\csname langci@mv.base.change.arc-e.q\endcsname{0.521}
\expandafter\def\csname langci@mv.base.change.avg\endcsname{\ensuremath{-0.87}}
\expandafter\def\csname langci@mv.base.change.avg.hi\endcsname{\ensuremath{-0.15}}
\expandafter\def\csname langci@mv.base.change.avg.lo\endcsname{\ensuremath{-1.56}}
\expandafter\def\csname langci@mv.base.change.avg.q\endcsname{0.042}
\expandafter\def\csname langci@mv.base.change.boolq\endcsname{\ensuremath{-0.9}}
\expandafter\def\csname langci@mv.base.change.boolq.hi\endcsname{\ensuremath{+0.5}}
\expandafter\def\csname langci@mv.base.change.boolq.lo\endcsname{\ensuremath{-2.4}}
\expandafter\def\csname langci@mv.base.change.boolq.q\endcsname{0.408}
\expandafter\def\csname langci@mv.base.change.copa\endcsname{\ensuremath{-4.0}}
\expandafter\def\csname langci@mv.base.change.copa.hi\endcsname{\ensuremath{+2.0}}
\expandafter\def\csname langci@mv.base.change.copa.lo\endcsname{\ensuremath{-10.0}}
\expandafter\def\csname langci@mv.base.change.copa.q\endcsname{0.467}
\expandafter\def\csname langci@mv.base.change.csqa\endcsname{\ensuremath{-2.5}}
\expandafter\def\csname langci@mv.base.change.csqa.hi\endcsname{\ensuremath{-0.4}}
\expandafter\def\csname langci@mv.base.change.csqa.lo\endcsname{\ensuremath{-4.7}}
\expandafter\def\csname langci@mv.base.change.csqa.q\endcsname{0.083}
\expandafter\def\csname langci@mv.base.change.hellas\endcsname{\ensuremath{-1.4}}
\expandafter\def\csname langci@mv.base.change.hellas.hi\endcsname{\ensuremath{-0.8}}
\expandafter\def\csname langci@mv.base.change.hellas.lo\endcsname{\ensuremath{-1.9}}
\expandafter\def\csname langci@mv.base.change.hellas.q\endcsname{0.007}
\expandafter\def\csname langci@mv.base.change.lambada\endcsname{\ensuremath{+1.2}}
\expandafter\def\csname langci@mv.base.change.lambada.hi\endcsname{\ensuremath{+2.0}}
\expandafter\def\csname langci@mv.base.change.lambada.lo\endcsname{\ensuremath{+0.4}}
\expandafter\def\csname langci@mv.base.change.lambada.q\endcsname{0.025}
\expandafter\def\csname langci@mv.base.change.mmlu\endcsname{\ensuremath{-0.9}}
\expandafter\def\csname langci@mv.base.change.mmlu.hi\endcsname{\ensuremath{-0.2}}
\expandafter\def\csname langci@mv.base.change.mmlu.lo\endcsname{\ensuremath{-1.5}}
\expandafter\def\csname langci@mv.base.change.mmlu.q\endcsname{0.056}
\expandafter\def\csname langci@mv.base.change.obqa\endcsname{\ensuremath{-2.4}}
\expandafter\def\csname langci@mv.base.change.obqa.hi\endcsname{\ensuremath{-0.4}}
\expandafter\def\csname langci@mv.base.change.obqa.lo\endcsname{\ensuremath{-4.6}}
\expandafter\def\csname langci@mv.base.change.obqa.q\endcsname{0.087}
\expandafter\def\csname langci@mv.base.change.piqa\endcsname{\ensuremath{-0.7}}
\expandafter\def\csname langci@mv.base.change.piqa.hi\endcsname{\ensuremath{+0.3}}
\expandafter\def\csname langci@mv.base.change.piqa.lo\endcsname{\ensuremath{-1.7}}
\expandafter\def\csname langci@mv.base.change.piqa.q\endcsname{0.408}
\expandafter\def\csname langci@mv.base.change.winog\endcsname{\ensuremath{+0.2}}
\expandafter\def\csname langci@mv.base.change.winog.hi\endcsname{\ensuremath{+2.0}}
\expandafter\def\csname langci@mv.base.change.winog.lo\endcsname{\ensuremath{-1.6}}
\expandafter\def\csname langci@mv.base.change.winog.q\endcsname{0.921}
\expandafter\def\csname langci@mv.base.copa\endcsname{67.0}
\expandafter\def\csname langci@mv.base.csqa\endcsname{48.8}
\expandafter\def\csname langci@mv.base.hellas\endcsname{53.1}
\expandafter\def\csname langci@mv.base.lambada\endcsname{49.4}
\expandafter\def\csname langci@mv.base.mmlu\endcsname{41.1}
\expandafter\def\csname langci@mv.base.obqa\endcsname{31.8}
\expandafter\def\csname langci@mv.base.piqa\endcsname{69.7}
\expandafter\def\csname langci@mv.base.winog\endcsname{57.9}
\expandafter\def\csname langci@mv.base4k.arc-c\endcsname{40.3}
\expandafter\def\csname langci@mv.base4k.arc-e\endcsname{70.9}
\expandafter\def\csname langci@mv.base4k.avg\endcsname{55.82}
\expandafter\def\csname langci@mv.base4k.boolq\endcsname{73.5}
\expandafter\def\csname langci@mv.base4k.copa\endcsname{71.0}
\expandafter\def\csname langci@mv.base4k.csqa\endcsname{51.4}
\expandafter\def\csname langci@mv.base4k.hellas\endcsname{54.5}
\expandafter\def\csname langci@mv.base4k.lambada\endcsname{48.1}
\expandafter\def\csname langci@mv.base4k.mmlu\endcsname{41.9}
\expandafter\def\csname langci@mv.base4k.obqa\endcsname{34.2}
\expandafter\def\csname langci@mv.base4k.piqa\endcsname{70.4}
\expandafter\def\csname langci@mv.base4k.winog\endcsname{57.8}
\expandafter\def\csname langci@mv.dpo-ot3.arc-c\endcsname{39.7}
\expandafter\def\csname langci@mv.dpo-ot3.arc-e\endcsname{70.0}
\expandafter\def\csname langci@mv.dpo-ot3.avg\endcsname{55.74}
\expandafter\def\csname langci@mv.dpo-ot3.boolq\endcsname{73.3}
\expandafter\def\csname langci@mv.dpo-ot3.change.arc-c\endcsname{\ensuremath{+0.5}}
\expandafter\def\csname langci@mv.dpo-ot3.change.arc-c.hi\endcsname{\ensuremath{+1.5}}
\expandafter\def\csname langci@mv.dpo-ot3.change.arc-c.lo\endcsname{\ensuremath{-0.6}}
\expandafter\def\csname langci@mv.dpo-ot3.change.arc-c.q\endcsname{0.586}
\expandafter\def\csname langci@mv.dpo-ot3.change.arc-e\endcsname{\ensuremath{-0.5}}
\expandafter\def\csname langci@mv.dpo-ot3.change.arc-e.hi\endcsname{\ensuremath{+0.2}}
\expandafter\def\csname langci@mv.dpo-ot3.change.arc-e.lo\endcsname{\ensuremath{-1.2}}
\expandafter\def\csname langci@mv.dpo-ot3.change.arc-e.q\endcsname{0.279}
\expandafter\def\csname langci@mv.dpo-ot3.change.avg\endcsname{\ensuremath{+0.23}}
\expandafter\def\csname langci@mv.dpo-ot3.change.avg.hi\endcsname{\ensuremath{+0.67}}
\expandafter\def\csname langci@mv.dpo-ot3.change.avg.lo\endcsname{\ensuremath{-0.24}}
\expandafter\def\csname langci@mv.dpo-ot3.change.avg.q\endcsname{0.344}
\expandafter\def\csname langci@mv.dpo-ot3.change.boolq\endcsname{\ensuremath{+0.4}}
\expandafter\def\csname langci@mv.dpo-ot3.change.boolq.hi\endcsname{\ensuremath{+1.4}}
\expandafter\def\csname langci@mv.dpo-ot3.change.boolq.lo\endcsname{\ensuremath{-0.5}}
\expandafter\def\csname langci@mv.dpo-ot3.change.boolq.q\endcsname{0.577}
\expandafter\def\csname langci@mv.dpo-ot3.change.copa\endcsname{\ensuremath{+2.0}}
\expandafter\def\csname langci@mv.dpo-ot3.change.copa.hi\endcsname{\ensuremath{+6.0}}
\expandafter\def\csname langci@mv.dpo-ot3.change.copa.lo\endcsname{\ensuremath{-2.0}}
\expandafter\def\csname langci@mv.dpo-ot3.change.copa.q\endcsname{0.660}
\expandafter\def\csname langci@mv.dpo-ot3.change.csqa\endcsname{\ensuremath{+0.1}}
\expandafter\def\csname langci@mv.dpo-ot3.change.csqa.hi\endcsname{\ensuremath{+1.6}}
\expandafter\def\csname langci@mv.dpo-ot3.change.csqa.lo\endcsname{\ensuremath{-1.3}}
\expandafter\def\csname langci@mv.dpo-ot3.change.csqa.q\endcsname{0.962}
\expandafter\def\csname langci@mv.dpo-ot3.change.hellas\endcsname{\ensuremath{+0.4}}
\expandafter\def\csname langci@mv.dpo-ot3.change.hellas.hi\endcsname{\ensuremath{+0.8}}
\expandafter\def\csname langci@mv.dpo-ot3.change.hellas.lo\endcsname{\ensuremath{+0.1}}
\expandafter\def\csname langci@mv.dpo-ot3.change.hellas.q\endcsname{0.042}
\expandafter\def\csname langci@mv.dpo-ot3.change.lambada\endcsname{\ensuremath{-1.3}}
\expandafter\def\csname langci@mv.dpo-ot3.change.lambada.hi\endcsname{\ensuremath{-0.7}}
\expandafter\def\csname langci@mv.dpo-ot3.change.lambada.lo\endcsname{\ensuremath{-1.8}}
\expandafter\def\csname langci@mv.dpo-ot3.change.lambada.q\endcsname{0.007}
\expandafter\def\csname langci@mv.dpo-ot3.change.mmlu\endcsname{\ensuremath{-0.7}}
\expandafter\def\csname langci@mv.dpo-ot3.change.mmlu.hi\endcsname{\ensuremath{-0.1}}
\expandafter\def\csname langci@mv.dpo-ot3.change.mmlu.lo\endcsname{\ensuremath{-1.2}}
\expandafter\def\csname langci@mv.dpo-ot3.change.mmlu.q\endcsname{0.050}
\expandafter\def\csname langci@mv.dpo-ot3.change.obqa\endcsname{\ensuremath{-0.6}}
\expandafter\def\csname langci@mv.dpo-ot3.change.obqa.hi\endcsname{\ensuremath{+0.4}}
\expandafter\def\csname langci@mv.dpo-ot3.change.obqa.lo\endcsname{\ensuremath{-1.6}}
\expandafter\def\csname langci@mv.dpo-ot3.change.obqa.q\endcsname{0.521}
\expandafter\def\csname langci@mv.dpo-ot3.change.piqa\endcsname{\ensuremath{+0.6}}
\expandafter\def\csname langci@mv.dpo-ot3.change.piqa.hi\endcsname{\ensuremath{+1.3}}
\expandafter\def\csname langci@mv.dpo-ot3.change.piqa.lo\endcsname{\ensuremath{-0.1}}
\expandafter\def\csname langci@mv.dpo-ot3.change.piqa.q\endcsname{0.267}
\expandafter\def\csname langci@mv.dpo-ot3.change.winog\endcsname{\ensuremath{+1.5}}
\expandafter\def\csname langci@mv.dpo-ot3.change.winog.hi\endcsname{\ensuremath{+3.0}}
\expandafter\def\csname langci@mv.dpo-ot3.change.winog.lo\endcsname{\ensuremath{+0.2}}
\expandafter\def\csname langci@mv.dpo-ot3.change.winog.q\endcsname{0.091}
\expandafter\def\csname langci@mv.dpo-ot3.copa\endcsname{71.0}
\expandafter\def\csname langci@mv.dpo-ot3.csqa\endcsname{50.4}
\expandafter\def\csname langci@mv.dpo-ot3.from-base.arc-c\endcsname{\ensuremath{-2.0}}
\expandafter\def\csname langci@mv.dpo-ot3.from-base.arc-c.hi\endcsname{\ensuremath{-0.3}}
\expandafter\def\csname langci@mv.dpo-ot3.from-base.arc-c.lo\endcsname{\ensuremath{-3.6}}
\expandafter\def\csname langci@mv.dpo-ot3.from-base.arc-c.q\endcsname{0.056}
\expandafter\def\csname langci@mv.dpo-ot3.from-base.arc-e\endcsname{\ensuremath{-1.4}}
\expandafter\def\csname langci@mv.dpo-ot3.from-base.arc-e.hi\endcsname{\ensuremath{-0.4}}
\expandafter\def\csname langci@mv.dpo-ot3.from-base.arc-e.lo\endcsname{\ensuremath{-2.4}}
\expandafter\def\csname langci@mv.dpo-ot3.from-base.arc-e.q\endcsname{0.042}
\expandafter\def\csname langci@mv.dpo-ot3.from-base.avg\endcsname{\ensuremath{+0.78}}
\expandafter\def\csname langci@mv.dpo-ot3.from-base.avg.hi\endcsname{\ensuremath{+1.41}}
\expandafter\def\csname langci@mv.dpo-ot3.from-base.avg.lo\endcsname{\ensuremath{+0.19}}
\expandafter\def\csname langci@mv.dpo-ot3.from-base.avg.q\endcsname{0.042}
\expandafter\def\csname langci@mv.dpo-ot3.from-base.boolq\endcsname{\ensuremath{+0.7}}
\expandafter\def\csname langci@mv.dpo-ot3.from-base.boolq.hi\endcsname{\ensuremath{+2.2}}
\expandafter\def\csname langci@mv.dpo-ot3.from-base.boolq.lo\endcsname{\ensuremath{-0.7}}
\expandafter\def\csname langci@mv.dpo-ot3.from-base.boolq.q\endcsname{0.569}
\expandafter\def\csname langci@mv.dpo-ot3.from-base.copa\endcsname{\ensuremath{+4.0}}
\expandafter\def\csname langci@mv.dpo-ot3.from-base.copa.hi\endcsname{\ensuremath{+9.0}}
\expandafter\def\csname langci@mv.dpo-ot3.from-base.copa.lo\endcsname{\ensuremath{+0.0}}
\expandafter\def\csname langci@mv.dpo-ot3.from-base.copa.q\endcsname{0.305}
\expandafter\def\csname langci@mv.dpo-ot3.from-base.csqa\endcsname{\ensuremath{+1.6}}
\expandafter\def\csname langci@mv.dpo-ot3.from-base.csqa.hi\endcsname{\ensuremath{+3.8}}
\expandafter\def\csname langci@mv.dpo-ot3.from-base.csqa.lo\endcsname{\ensuremath{-0.7}}
\expandafter\def\csname langci@mv.dpo-ot3.from-base.csqa.q\endcsname{0.395}
\expandafter\def\csname langci@mv.dpo-ot3.from-base.hellas\endcsname{\ensuremath{+2.3}}
\expandafter\def\csname langci@mv.dpo-ot3.from-base.hellas.hi\endcsname{\ensuremath{+2.9}}
\expandafter\def\csname langci@mv.dpo-ot3.from-base.hellas.lo\endcsname{\ensuremath{+1.8}}
\expandafter\def\csname langci@mv.dpo-ot3.from-base.hellas.q\endcsname{0.007}
\expandafter\def\csname langci@mv.dpo-ot3.from-base.lambada\endcsname{\ensuremath{-0.5}}
\expandafter\def\csname langci@mv.dpo-ot3.from-base.lambada.hi\endcsname{\ensuremath{+0.3}}
\expandafter\def\csname langci@mv.dpo-ot3.from-base.lambada.lo\endcsname{\ensuremath{-1.2}}
\expandafter\def\csname langci@mv.dpo-ot3.from-base.lambada.q\endcsname{0.459}
\expandafter\def\csname langci@mv.dpo-ot3.from-base.mmlu\endcsname{\ensuremath{+0.3}}
\expandafter\def\csname langci@mv.dpo-ot3.from-base.mmlu.hi\endcsname{\ensuremath{+1.0}}
\expandafter\def\csname langci@mv.dpo-ot3.from-base.mmlu.lo\endcsname{\ensuremath{-0.5}}
\expandafter\def\csname langci@mv.dpo-ot3.from-base.mmlu.q\endcsname{0.663}
\expandafter\def\csname langci@mv.dpo-ot3.from-base.obqa\endcsname{\ensuremath{+2.0}}
\expandafter\def\csname langci@mv.dpo-ot3.from-base.obqa.hi\endcsname{\ensuremath{+3.8}}
\expandafter\def\csname langci@mv.dpo-ot3.from-base.obqa.lo\endcsname{\ensuremath{+0.2}}
\expandafter\def\csname langci@mv.dpo-ot3.from-base.obqa.q\endcsname{0.129}
\expandafter\def\csname langci@mv.dpo-ot3.from-base.piqa\endcsname{\ensuremath{+0.7}}
\expandafter\def\csname langci@mv.dpo-ot3.from-base.piqa.hi\endcsname{\ensuremath{+1.6}}
\expandafter\def\csname langci@mv.dpo-ot3.from-base.piqa.lo\endcsname{\ensuremath{-0.3}}
\expandafter\def\csname langci@mv.dpo-ot3.from-base.piqa.q\endcsname{0.395}
\expandafter\def\csname langci@mv.dpo-ot3.from-base.winog\endcsname{\ensuremath{+0.9}}
\expandafter\def\csname langci@mv.dpo-ot3.from-base.winog.hi\endcsname{\ensuremath{+2.9}}
\expandafter\def\csname langci@mv.dpo-ot3.from-base.winog.lo\endcsname{\ensuremath{-1.2}}
\expandafter\def\csname langci@mv.dpo-ot3.from-base.winog.q\endcsname{0.586}
\expandafter\def\csname langci@mv.dpo-ot3.hellas\endcsname{55.5}
\expandafter\def\csname langci@mv.dpo-ot3.lambada\endcsname{48.9}
\expandafter\def\csname langci@mv.dpo-ot3.mmlu\endcsname{41.3}
\expandafter\def\csname langci@mv.dpo-ot3.obqa\endcsname{33.8}
\expandafter\def\csname langci@mv.dpo-ot3.piqa\endcsname{70.4}
\expandafter\def\csname langci@mv.dpo-ot3.winog\endcsname{58.9}
\expandafter\def\csname langci@mv.dpo.arc-c\endcsname{39.2}
\expandafter\def\csname langci@mv.dpo.arc-e\endcsname{70.5}
\expandafter\def\csname langci@mv.dpo.avg\endcsname{55.51}
\expandafter\def\csname langci@mv.dpo.boolq\endcsname{72.9}
\expandafter\def\csname langci@mv.dpo.change.arc-c\endcsname{\ensuremath{+0.0}}
\expandafter\def\csname langci@mv.dpo.change.arc-c.hi\endcsname{\ensuremath{+0.4}}
\expandafter\def\csname langci@mv.dpo.change.arc-c.lo\endcsname{\ensuremath{-0.4}}
\expandafter\def\csname langci@mv.dpo.change.arc-c.q\endcsname{1.000}
\expandafter\def\csname langci@mv.dpo.change.arc-e\endcsname{\ensuremath{+0.3}}
\expandafter\def\csname langci@mv.dpo.change.arc-e.hi\endcsname{\ensuremath{+0.6}}
\expandafter\def\csname langci@mv.dpo.change.arc-e.lo\endcsname{\ensuremath{+0.1}}
\expandafter\def\csname langci@mv.dpo.change.arc-e.q\endcsname{0.037}
\expandafter\def\csname langci@mv.dpo.change.avg\endcsname{\ensuremath{+0.06}}
\expandafter\def\csname langci@mv.dpo.change.avg.hi\endcsname{\ensuremath{+0.13}}
\expandafter\def\csname langci@mv.dpo.change.avg.lo\endcsname{\ensuremath{-0.01}}
\expandafter\def\csname langci@mv.dpo.change.avg.q\endcsname{0.152}
\expandafter\def\csname langci@mv.dpo.change.boolq\endcsname{\ensuremath{-0.1}}
\expandafter\def\csname langci@mv.dpo.change.boolq.hi\endcsname{\ensuremath{+0.1}}
\expandafter\def\csname langci@mv.dpo.change.boolq.lo\endcsname{\ensuremath{-0.2}}
\expandafter\def\csname langci@mv.dpo.change.boolq.q\endcsname{0.741}
\expandafter\def\csname langci@mv.dpo.change.copa\endcsname{\ensuremath{+0.0}}
\expandafter\def\csname langci@mv.dpo.change.copa.hi\endcsname{\ensuremath{+0.0}}
\expandafter\def\csname langci@mv.dpo.change.copa.lo\endcsname{\ensuremath{+0.0}}
\expandafter\def\csname langci@mv.dpo.change.copa.q\endcsname{1.000}
\expandafter\def\csname langci@mv.dpo.change.csqa\endcsname{\ensuremath{-0.1}}
\expandafter\def\csname langci@mv.dpo.change.csqa.hi\endcsname{\ensuremath{+0.0}}
\expandafter\def\csname langci@mv.dpo.change.csqa.lo\endcsname{\ensuremath{-0.2}}
\expandafter\def\csname langci@mv.dpo.change.csqa.q\endcsname{0.821}
\expandafter\def\csname langci@mv.dpo.change.hellas\endcsname{\ensuremath{+0.1}}
\expandafter\def\csname langci@mv.dpo.change.hellas.hi\endcsname{\ensuremath{+0.2}}
\expandafter\def\csname langci@mv.dpo.change.hellas.lo\endcsname{\ensuremath{+0.0}}
\expandafter\def\csname langci@mv.dpo.change.hellas.q\endcsname{0.042}
\expandafter\def\csname langci@mv.dpo.change.lambada\endcsname{\ensuremath{+0.2}}
\expandafter\def\csname langci@mv.dpo.change.lambada.hi\endcsname{\ensuremath{+0.4}}
\expandafter\def\csname langci@mv.dpo.change.lambada.lo\endcsname{\ensuremath{+0.0}}
\expandafter\def\csname langci@mv.dpo.change.lambada.q\endcsname{0.083}
\expandafter\def\csname langci@mv.dpo.change.mmlu\endcsname{\ensuremath{+0.1}}
\expandafter\def\csname langci@mv.dpo.change.mmlu.hi\endcsname{\ensuremath{+0.2}}
\expandafter\def\csname langci@mv.dpo.change.mmlu.lo\endcsname{\ensuremath{+0.0}}
\expandafter\def\csname langci@mv.dpo.change.mmlu.q\endcsname{0.395}
\expandafter\def\csname langci@mv.dpo.change.obqa\endcsname{\ensuremath{+0.2}}
\expandafter\def\csname langci@mv.dpo.change.obqa.hi\endcsname{\ensuremath{+0.6}}
\expandafter\def\csname langci@mv.dpo.change.obqa.lo\endcsname{\ensuremath{+0.0}}
\expandafter\def\csname langci@mv.dpo.change.obqa.q\endcsname{0.821}
\expandafter\def\csname langci@mv.dpo.change.piqa\endcsname{\ensuremath{-0.1}}
\expandafter\def\csname langci@mv.dpo.change.piqa.hi\endcsname{\ensuremath{+0.1}}
\expandafter\def\csname langci@mv.dpo.change.piqa.lo\endcsname{\ensuremath{-0.3}}
\expandafter\def\csname langci@mv.dpo.change.piqa.q\endcsname{0.841}
\expandafter\def\csname langci@mv.dpo.change.winog\endcsname{\ensuremath{-0.1}}
\expandafter\def\csname langci@mv.dpo.change.winog.hi\endcsname{\ensuremath{+0.2}}
\expandafter\def\csname langci@mv.dpo.change.winog.lo\endcsname{\ensuremath{-0.3}}
\expandafter\def\csname langci@mv.dpo.change.winog.q\endcsname{0.857}
\expandafter\def\csname langci@mv.dpo.copa\endcsname{69.0}
\expandafter\def\csname langci@mv.dpo.csqa\endcsname{50.3}
\expandafter\def\csname langci@mv.dpo.from-base.arc-c\endcsname{\ensuremath{-2.5}}
\expandafter\def\csname langci@mv.dpo.from-base.arc-c.hi\endcsname{\ensuremath{-0.9}}
\expandafter\def\csname langci@mv.dpo.from-base.arc-c.lo\endcsname{\ensuremath{-4.1}}
\expandafter\def\csname langci@mv.dpo.from-base.arc-c.q\endcsname{0.032}
\expandafter\def\csname langci@mv.dpo.from-base.arc-e\endcsname{\ensuremath{-0.9}}
\expandafter\def\csname langci@mv.dpo.from-base.arc-e.hi\endcsname{\ensuremath{+0.2}}
\expandafter\def\csname langci@mv.dpo.from-base.arc-e.lo\endcsname{\ensuremath{-1.9}}
\expandafter\def\csname langci@mv.dpo.from-base.arc-e.q\endcsname{0.267}
\expandafter\def\csname langci@mv.dpo.from-base.avg\endcsname{\ensuremath{+0.56}}
\expandafter\def\csname langci@mv.dpo.from-base.avg.hi\endcsname{\ensuremath{+1.18}}
\expandafter\def\csname langci@mv.dpo.from-base.avg.lo\endcsname{\ensuremath{-0.07}}
\expandafter\def\csname langci@mv.dpo.from-base.avg.q\endcsname{0.152}
\expandafter\def\csname langci@mv.dpo.from-base.boolq\endcsname{\ensuremath{+0.3}}
\expandafter\def\csname langci@mv.dpo.from-base.boolq.hi\endcsname{\ensuremath{+1.7}}
\expandafter\def\csname langci@mv.dpo.from-base.boolq.lo\endcsname{\ensuremath{-1.1}}
\expandafter\def\csname langci@mv.dpo.from-base.boolq.q\endcsname{0.814}
\expandafter\def\csname langci@mv.dpo.from-base.copa\endcsname{\ensuremath{+2.0}}
\expandafter\def\csname langci@mv.dpo.from-base.copa.hi\endcsname{\ensuremath{+7.0}}
\expandafter\def\csname langci@mv.dpo.from-base.copa.lo\endcsname{\ensuremath{-3.0}}
\expandafter\def\csname langci@mv.dpo.from-base.copa.q\endcsname{0.667}
\expandafter\def\csname langci@mv.dpo.from-base.csqa\endcsname{\ensuremath{+1.5}}
\expandafter\def\csname langci@mv.dpo.from-base.csqa.hi\endcsname{\ensuremath{+3.8}}
\expandafter\def\csname langci@mv.dpo.from-base.csqa.lo\endcsname{\ensuremath{-0.8}}
\expandafter\def\csname langci@mv.dpo.from-base.csqa.q\endcsname{0.411}
\expandafter\def\csname langci@mv.dpo.from-base.hellas\endcsname{\ensuremath{+1.9}}
\expandafter\def\csname langci@mv.dpo.from-base.hellas.hi\endcsname{\ensuremath{+2.4}}
\expandafter\def\csname langci@mv.dpo.from-base.hellas.lo\endcsname{\ensuremath{+1.4}}
\expandafter\def\csname langci@mv.dpo.from-base.hellas.q\endcsname{0.007}
\expandafter\def\csname langci@mv.dpo.from-base.lambada\endcsname{\ensuremath{+0.8}}
\expandafter\def\csname langci@mv.dpo.from-base.lambada.hi\endcsname{\ensuremath{+1.6}}
\expandafter\def\csname langci@mv.dpo.from-base.lambada.lo\endcsname{\ensuremath{+0.0}}
\expandafter\def\csname langci@mv.dpo.from-base.lambada.q\endcsname{0.133}
\expandafter\def\csname langci@mv.dpo.from-base.mmlu\endcsname{\ensuremath{+0.9}}
\expandafter\def\csname langci@mv.dpo.from-base.mmlu.hi\endcsname{\ensuremath{+1.6}}
\expandafter\def\csname langci@mv.dpo.from-base.mmlu.lo\endcsname{\ensuremath{+0.2}}
\expandafter\def\csname langci@mv.dpo.from-base.mmlu.q\endcsname{0.056}
\expandafter\def\csname langci@mv.dpo.from-base.obqa\endcsname{\ensuremath{+2.6}}
\expandafter\def\csname langci@mv.dpo.from-base.obqa.hi\endcsname{\ensuremath{+4.4}}
\expandafter\def\csname langci@mv.dpo.from-base.obqa.lo\endcsname{\ensuremath{+0.6}}
\expandafter\def\csname langci@mv.dpo.from-base.obqa.q\endcsname{0.042}
\expandafter\def\csname langci@mv.dpo.from-base.piqa\endcsname{\ensuremath{+0.1}}
\expandafter\def\csname langci@mv.dpo.from-base.piqa.hi\endcsname{\ensuremath{+1.0}}
\expandafter\def\csname langci@mv.dpo.from-base.piqa.lo\endcsname{\ensuremath{-0.9}}
\expandafter\def\csname langci@mv.dpo.from-base.piqa.q\endcsname{0.962}
\expandafter\def\csname langci@mv.dpo.from-base.winog\endcsname{\ensuremath{-0.6}}
\expandafter\def\csname langci@mv.dpo.from-base.winog.hi\endcsname{\ensuremath{+1.5}}
\expandafter\def\csname langci@mv.dpo.from-base.winog.lo\endcsname{\ensuremath{-2.6}}
\expandafter\def\csname langci@mv.dpo.from-base.winog.q\endcsname{0.741}
\expandafter\def\csname langci@mv.dpo.hellas\endcsname{55.0}
\expandafter\def\csname langci@mv.dpo.lambada\endcsname{50.2}
\expandafter\def\csname langci@mv.dpo.mmlu\endcsname{42.0}
\expandafter\def\csname langci@mv.dpo.obqa\endcsname{34.4}
\expandafter\def\csname langci@mv.dpo.piqa\endcsname{69.8}
\expandafter\def\csname langci@mv.dpo.winog\endcsname{57.4}
\expandafter\def\csname langci@mv.ot3.arc-c\endcsname{42.5}
\expandafter\def\csname langci@mv.ot3.arc-e\endcsname{70.9}
\expandafter\def\csname langci@mv.ot3.avg\endcsname{55.64}
\expandafter\def\csname langci@mv.ot3.boolq\endcsname{74.5}
\expandafter\def\csname langci@mv.ot3.change.arc-c\endcsname{\ensuremath{+0.9}}
\expandafter\def\csname langci@mv.ot3.change.arc-c.hi\endcsname{\ensuremath{+2.1}}
\expandafter\def\csname langci@mv.ot3.change.arc-c.lo\endcsname{\ensuremath{-0.4}}
\expandafter\def\csname langci@mv.ot3.change.arc-c.q\endcsname{0.395}
\expandafter\def\csname langci@mv.ot3.change.arc-e\endcsname{\ensuremath{-0.5}}
\expandafter\def\csname langci@mv.ot3.change.arc-e.hi\endcsname{\ensuremath{+0.2}}
\expandafter\def\csname langci@mv.ot3.change.arc-e.lo\endcsname{\ensuremath{-1.3}}
\expandafter\def\csname langci@mv.ot3.change.arc-e.q\endcsname{0.326}
\expandafter\def\csname langci@mv.ot3.change.avg\endcsname{\ensuremath{+0.68}}
\expandafter\def\csname langci@mv.ot3.change.avg.hi\endcsname{\ensuremath{+1.10}}
\expandafter\def\csname langci@mv.ot3.change.avg.lo\endcsname{\ensuremath{+0.30}}
\expandafter\def\csname langci@mv.ot3.change.avg.q\endcsname{0.005}
\expandafter\def\csname langci@mv.ot3.change.boolq\endcsname{\ensuremath{+1.9}}
\expandafter\def\csname langci@mv.ot3.change.boolq.hi\endcsname{\ensuremath{+3.0}}
\expandafter\def\csname langci@mv.ot3.change.boolq.lo\endcsname{\ensuremath{+0.9}}
\expandafter\def\csname langci@mv.ot3.change.boolq.q\endcsname{0.017}
\expandafter\def\csname langci@mv.ot3.change.copa\endcsname{\ensuremath{+2.0}}
\expandafter\def\csname langci@mv.ot3.change.copa.hi\endcsname{\ensuremath{+5.0}}
\expandafter\def\csname langci@mv.ot3.change.copa.lo\endcsname{\ensuremath{+0.0}}
\expandafter\def\csname langci@mv.ot3.change.copa.q\endcsname{0.472}
\expandafter\def\csname langci@mv.ot3.change.csqa\endcsname{\ensuremath{+0.3}}
\expandafter\def\csname langci@mv.ot3.change.csqa.hi\endcsname{\ensuremath{+2.0}}
\expandafter\def\csname langci@mv.ot3.change.csqa.lo\endcsname{\ensuremath{-1.1}}
\expandafter\def\csname langci@mv.ot3.change.csqa.q\endcsname{0.821}
\expandafter\def\csname langci@mv.ot3.change.hellas\endcsname{\ensuremath{+1.0}}
\expandafter\def\csname langci@mv.ot3.change.hellas.hi\endcsname{\ensuremath{+1.4}}
\expandafter\def\csname langci@mv.ot3.change.hellas.lo\endcsname{\ensuremath{+0.6}}
\expandafter\def\csname langci@mv.ot3.change.hellas.q\endcsname{0.007}
\expandafter\def\csname langci@mv.ot3.change.lambada\endcsname{\ensuremath{-0.7}}
\expandafter\def\csname langci@mv.ot3.change.lambada.hi\endcsname{\ensuremath{-0.1}}
\expandafter\def\csname langci@mv.ot3.change.lambada.lo\endcsname{\ensuremath{-1.2}}
\expandafter\def\csname langci@mv.ot3.change.lambada.q\endcsname{0.091}
\expandafter\def\csname langci@mv.ot3.change.mmlu\endcsname{\ensuremath{+0.2}}
\expandafter\def\csname langci@mv.ot3.change.mmlu.hi\endcsname{\ensuremath{+0.8}}
\expandafter\def\csname langci@mv.ot3.change.mmlu.lo\endcsname{\ensuremath{-0.4}}
\expandafter\def\csname langci@mv.ot3.change.mmlu.q\endcsname{0.660}
\expandafter\def\csname langci@mv.ot3.change.obqa\endcsname{\ensuremath{+1.4}}
\expandafter\def\csname langci@mv.ot3.change.obqa.hi\endcsname{\ensuremath{+2.8}}
\expandafter\def\csname langci@mv.ot3.change.obqa.lo\endcsname{\ensuremath{+0.0}}
\expandafter\def\csname langci@mv.ot3.change.obqa.q\endcsname{0.186}
\expandafter\def\csname langci@mv.ot3.change.piqa\endcsname{\ensuremath{+0.4}}
\expandafter\def\csname langci@mv.ot3.change.piqa.hi\endcsname{\ensuremath{+1.2}}
\expandafter\def\csname langci@mv.ot3.change.piqa.lo\endcsname{\ensuremath{-0.4}}
\expandafter\def\csname langci@mv.ot3.change.piqa.q\endcsname{0.555}
\expandafter\def\csname langci@mv.ot3.change.winog\endcsname{\ensuremath{+0.7}}
\expandafter\def\csname langci@mv.ot3.change.winog.hi\endcsname{\ensuremath{+2.0}}
\expandafter\def\csname langci@mv.ot3.change.winog.lo\endcsname{\ensuremath{-0.6}}
\expandafter\def\csname langci@mv.ot3.change.winog.q\endcsname{0.521}
\expandafter\def\csname langci@mv.ot3.copa\endcsname{69.0}
\expandafter\def\csname langci@mv.ot3.csqa\endcsname{49.1}
\expandafter\def\csname langci@mv.ot3.hellas\endcsname{54.1}
\expandafter\def\csname langci@mv.ot3.lambada\endcsname{48.7}
\expandafter\def\csname langci@mv.ot3.mmlu\endcsname{41.3}
\expandafter\def\csname langci@mv.ot3.obqa\endcsname{33.2}
\expandafter\def\csname langci@mv.ot3.piqa\endcsname{70.1}
\expandafter\def\csname langci@mv.ot3.winog\endcsname{58.6}
\expandafter\def\csname langci@mv.sft-ot3.arc-c\endcsname{39.3}
\expandafter\def\csname langci@mv.sft-ot3.arc-e\endcsname{70.3}
\expandafter\def\csname langci@mv.sft-ot3.avg\endcsname{55.68}
\expandafter\def\csname langci@mv.sft-ot3.boolq\endcsname{73.5}
\expandafter\def\csname langci@mv.sft-ot3.change.arc-c\endcsname{\ensuremath{+0.2}}
\expandafter\def\csname langci@mv.sft-ot3.change.arc-c.hi\endcsname{\ensuremath{+1.2}}
\expandafter\def\csname langci@mv.sft-ot3.change.arc-c.lo\endcsname{\ensuremath{-0.9}}
\expandafter\def\csname langci@mv.sft-ot3.change.arc-c.q\endcsname{0.887}
\expandafter\def\csname langci@mv.sft-ot3.change.arc-e\endcsname{\ensuremath{+0.1}}
\expandafter\def\csname langci@mv.sft-ot3.change.arc-e.hi\endcsname{\ensuremath{+0.8}}
\expandafter\def\csname langci@mv.sft-ot3.change.arc-e.lo\endcsname{\ensuremath{-0.6}}
\expandafter\def\csname langci@mv.sft-ot3.change.arc-e.q\endcsname{0.921}
\expandafter\def\csname langci@mv.sft-ot3.change.avg\endcsname{\ensuremath{+0.23}}
\expandafter\def\csname langci@mv.sft-ot3.change.avg.hi\endcsname{\ensuremath{+0.66}}
\expandafter\def\csname langci@mv.sft-ot3.change.avg.lo\endcsname{\ensuremath{-0.23}}
\expandafter\def\csname langci@mv.sft-ot3.change.avg.q\endcsname{0.344}
\expandafter\def\csname langci@mv.sft-ot3.change.boolq\endcsname{\ensuremath{+0.6}}
\expandafter\def\csname langci@mv.sft-ot3.change.boolq.hi\endcsname{\ensuremath{+1.6}}
\expandafter\def\csname langci@mv.sft-ot3.change.boolq.lo\endcsname{\ensuremath{-0.4}}
\expandafter\def\csname langci@mv.sft-ot3.change.boolq.q\endcsname{0.429}
\expandafter\def\csname langci@mv.sft-ot3.change.copa\endcsname{\ensuremath{+2.0}}
\expandafter\def\csname langci@mv.sft-ot3.change.copa.hi\endcsname{\ensuremath{+6.0}}
\expandafter\def\csname langci@mv.sft-ot3.change.copa.lo\endcsname{\ensuremath{-2.0}}
\expandafter\def\csname langci@mv.sft-ot3.change.copa.q\endcsname{0.660}
\expandafter\def\csname langci@mv.sft-ot3.change.csqa\endcsname{\ensuremath{-0.7}}
\expandafter\def\csname langci@mv.sft-ot3.change.csqa.hi\endcsname{\ensuremath{+0.8}}
\expandafter\def\csname langci@mv.sft-ot3.change.csqa.lo\endcsname{\ensuremath{-2.2}}
\expandafter\def\csname langci@mv.sft-ot3.change.csqa.q\endcsname{0.586}
\expandafter\def\csname langci@mv.sft-ot3.change.hellas\endcsname{\ensuremath{+0.4}}
\expandafter\def\csname langci@mv.sft-ot3.change.hellas.hi\endcsname{\ensuremath{+0.7}}
\expandafter\def\csname langci@mv.sft-ot3.change.hellas.lo\endcsname{\ensuremath{+0.1}}
\expandafter\def\csname langci@mv.sft-ot3.change.hellas.q\endcsname{0.078}
\expandafter\def\csname langci@mv.sft-ot3.change.lambada\endcsname{\ensuremath{-1.0}}
\expandafter\def\csname langci@mv.sft-ot3.change.lambada.hi\endcsname{\ensuremath{-0.4}}
\expandafter\def\csname langci@mv.sft-ot3.change.lambada.lo\endcsname{\ensuremath{-1.6}}
\expandafter\def\csname langci@mv.sft-ot3.change.lambada.q\endcsname{0.017}
\expandafter\def\csname langci@mv.sft-ot3.change.mmlu\endcsname{\ensuremath{-0.6}}
\expandafter\def\csname langci@mv.sft-ot3.change.mmlu.hi\endcsname{\ensuremath{-0.1}}
\expandafter\def\csname langci@mv.sft-ot3.change.mmlu.lo\endcsname{\ensuremath{-1.2}}
\expandafter\def\csname langci@mv.sft-ot3.change.mmlu.q\endcsname{0.098}
\expandafter\def\csname langci@mv.sft-ot3.change.obqa\endcsname{\ensuremath{+0.2}}
\expandafter\def\csname langci@mv.sft-ot3.change.obqa.hi\endcsname{\ensuremath{+1.0}}
\expandafter\def\csname langci@mv.sft-ot3.change.obqa.lo\endcsname{\ensuremath{-0.6}}
\expandafter\def\csname langci@mv.sft-ot3.change.obqa.q\endcsname{0.887}
\expandafter\def\csname langci@mv.sft-ot3.change.piqa\endcsname{\ensuremath{+0.3}}
\expandafter\def\csname langci@mv.sft-ot3.change.piqa.hi\endcsname{\ensuremath{+1.0}}
\expandafter\def\csname langci@mv.sft-ot3.change.piqa.lo\endcsname{\ensuremath{-0.5}}
\expandafter\def\csname langci@mv.sft-ot3.change.piqa.q\endcsname{0.663}
\expandafter\def\csname langci@mv.sft-ot3.change.winog\endcsname{\ensuremath{+1.2}}
\expandafter\def\csname langci@mv.sft-ot3.change.winog.hi\endcsname{\ensuremath{+2.7}}
\expandafter\def\csname langci@mv.sft-ot3.change.winog.lo\endcsname{\ensuremath{-0.1}}
\expandafter\def\csname langci@mv.sft-ot3.change.winog.q\endcsname{0.232}
\expandafter\def\csname langci@mv.sft-ot3.copa\endcsname{71.0}
\expandafter\def\csname langci@mv.sft-ot3.csqa\endcsname{49.6}
\expandafter\def\csname langci@mv.sft-ot3.from-base.arc-c\endcsname{\ensuremath{-2.3}}
\expandafter\def\csname langci@mv.sft-ot3.from-base.arc-c.hi\endcsname{\ensuremath{-0.7}}
\expandafter\def\csname langci@mv.sft-ot3.from-base.arc-c.lo\endcsname{\ensuremath{-3.9}}
\expandafter\def\csname langci@mv.sft-ot3.from-base.arc-c.q\endcsname{0.042}
\expandafter\def\csname langci@mv.sft-ot3.from-base.arc-e\endcsname{\ensuremath{-1.1}}
\expandafter\def\csname langci@mv.sft-ot3.from-base.arc-e.hi\endcsname{\ensuremath{-0.1}}
\expandafter\def\csname langci@mv.sft-ot3.from-base.arc-e.lo\endcsname{\ensuremath{-2.2}}
\expandafter\def\csname langci@mv.sft-ot3.from-base.arc-e.q\endcsname{0.115}
\expandafter\def\csname langci@mv.sft-ot3.from-base.avg\endcsname{\ensuremath{+0.72}}
\expandafter\def\csname langci@mv.sft-ot3.from-base.avg.hi\endcsname{\ensuremath{+1.35}}
\expandafter\def\csname langci@mv.sft-ot3.from-base.avg.lo\endcsname{\ensuremath{+0.12}}
\expandafter\def\csname langci@mv.sft-ot3.from-base.avg.q\endcsname{0.042}
\expandafter\def\csname langci@mv.sft-ot3.from-base.boolq\endcsname{\ensuremath{+0.9}}
\expandafter\def\csname langci@mv.sft-ot3.from-base.boolq.hi\endcsname{\ensuremath{+2.4}}
\expandafter\def\csname langci@mv.sft-ot3.from-base.boolq.lo\endcsname{\ensuremath{-0.5}}
\expandafter\def\csname langci@mv.sft-ot3.from-base.boolq.q\endcsname{0.411}
\expandafter\def\csname langci@mv.sft-ot3.from-base.copa\endcsname{\ensuremath{+4.0}}
\expandafter\def\csname langci@mv.sft-ot3.from-base.copa.hi\endcsname{\ensuremath{+9.0}}
\expandafter\def\csname langci@mv.sft-ot3.from-base.copa.lo\endcsname{\ensuremath{+0.0}}
\expandafter\def\csname langci@mv.sft-ot3.from-base.copa.q\endcsname{0.305}
\expandafter\def\csname langci@mv.sft-ot3.from-base.csqa\endcsname{\ensuremath{+0.8}}
\expandafter\def\csname langci@mv.sft-ot3.from-base.csqa.hi\endcsname{\ensuremath{+3.1}}
\expandafter\def\csname langci@mv.sft-ot3.from-base.csqa.lo\endcsname{\ensuremath{-1.4}}
\expandafter\def\csname langci@mv.sft-ot3.from-base.csqa.q\endcsname{0.663}
\expandafter\def\csname langci@mv.sft-ot3.from-base.hellas\endcsname{\ensuremath{+2.1}}
\expandafter\def\csname langci@mv.sft-ot3.from-base.hellas.hi\endcsname{\ensuremath{+2.6}}
\expandafter\def\csname langci@mv.sft-ot3.from-base.hellas.lo\endcsname{\ensuremath{+1.6}}
\expandafter\def\csname langci@mv.sft-ot3.from-base.hellas.q\endcsname{0.007}
\expandafter\def\csname langci@mv.sft-ot3.from-base.lambada\endcsname{\ensuremath{-0.4}}
\expandafter\def\csname langci@mv.sft-ot3.from-base.lambada.hi\endcsname{\ensuremath{+0.4}}
\expandafter\def\csname langci@mv.sft-ot3.from-base.lambada.lo\endcsname{\ensuremath{-1.2}}
\expandafter\def\csname langci@mv.sft-ot3.from-base.lambada.q\endcsname{0.521}
\expandafter\def\csname langci@mv.sft-ot3.from-base.mmlu\endcsname{\ensuremath{+0.2}}
\expandafter\def\csname langci@mv.sft-ot3.from-base.mmlu.hi\endcsname{\ensuremath{+1.0}}
\expandafter\def\csname langci@mv.sft-ot3.from-base.mmlu.lo\endcsname{\ensuremath{-0.5}}
\expandafter\def\csname langci@mv.sft-ot3.from-base.mmlu.q\endcsname{0.705}
\expandafter\def\csname langci@mv.sft-ot3.from-base.obqa\endcsname{\ensuremath{+2.6}}
\expandafter\def\csname langci@mv.sft-ot3.from-base.obqa.hi\endcsname{\ensuremath{+4.4}}
\expandafter\def\csname langci@mv.sft-ot3.from-base.obqa.lo\endcsname{\ensuremath{+0.8}}
\expandafter\def\csname langci@mv.sft-ot3.from-base.obqa.q\endcsname{0.042}
\expandafter\def\csname langci@mv.sft-ot3.from-base.piqa\endcsname{\ensuremath{+0.4}}
\expandafter\def\csname langci@mv.sft-ot3.from-base.piqa.hi\endcsname{\ensuremath{+1.4}}
\expandafter\def\csname langci@mv.sft-ot3.from-base.piqa.lo\endcsname{\ensuremath{-0.6}}
\expandafter\def\csname langci@mv.sft-ot3.from-base.piqa.q\endcsname{0.660}
\expandafter\def\csname langci@mv.sft-ot3.from-base.winog\endcsname{\ensuremath{+0.7}}
\expandafter\def\csname langci@mv.sft-ot3.from-base.winog.hi\endcsname{\ensuremath{+2.7}}
\expandafter\def\csname langci@mv.sft-ot3.from-base.winog.lo\endcsname{\ensuremath{-1.3}}
\expandafter\def\csname langci@mv.sft-ot3.from-base.winog.q\endcsname{0.663}
\expandafter\def\csname langci@mv.sft-ot3.hellas\endcsname{55.2}
\expandafter\def\csname langci@mv.sft-ot3.lambada\endcsname{49.0}
\expandafter\def\csname langci@mv.sft-ot3.mmlu\endcsname{41.3}
\expandafter\def\csname langci@mv.sft-ot3.obqa\endcsname{34.4}
\expandafter\def\csname langci@mv.sft-ot3.piqa\endcsname{70.1}
\expandafter\def\csname langci@mv.sft-ot3.winog\endcsname{58.6}
\expandafter\def\csname langci@mv.sft.arc-c\endcsname{39.2}
\expandafter\def\csname langci@mv.sft.arc-e\endcsname{70.2}
\expandafter\def\csname langci@mv.sft.avg\endcsname{55.45}
\expandafter\def\csname langci@mv.sft.boolq\endcsname{72.9}
\expandafter\def\csname langci@mv.sft.change.arc-c\endcsname{\ensuremath{-2.5}}
\expandafter\def\csname langci@mv.sft.change.arc-c.hi\endcsname{\ensuremath{-0.9}}
\expandafter\def\csname langci@mv.sft.change.arc-c.lo\endcsname{\ensuremath{-4.1}}
\expandafter\def\csname langci@mv.sft.change.arc-c.q\endcsname{0.042}
\expandafter\def\csname langci@mv.sft.change.arc-e\endcsname{\ensuremath{-1.2}}
\expandafter\def\csname langci@mv.sft.change.arc-e.hi\endcsname{\ensuremath{-0.1}}
\expandafter\def\csname langci@mv.sft.change.arc-e.lo\endcsname{\ensuremath{-2.2}}
\expandafter\def\csname langci@mv.sft.change.arc-e.q\endcsname{0.087}
\expandafter\def\csname langci@mv.sft.change.avg\endcsname{\ensuremath{+0.49}}
\expandafter\def\csname langci@mv.sft.change.avg.hi\endcsname{\ensuremath{+1.13}}
\expandafter\def\csname langci@mv.sft.change.avg.lo\endcsname{\ensuremath{-0.12}}
\expandafter\def\csname langci@mv.sft.change.avg.q\endcsname{0.167}
\expandafter\def\csname langci@mv.sft.change.boolq\endcsname{\ensuremath{+0.3}}
\expandafter\def\csname langci@mv.sft.change.boolq.hi\endcsname{\ensuremath{+1.7}}
\expandafter\def\csname langci@mv.sft.change.boolq.lo\endcsname{\ensuremath{-1.0}}
\expandafter\def\csname langci@mv.sft.change.boolq.q\endcsname{0.772}
\expandafter\def\csname langci@mv.sft.change.copa\endcsname{\ensuremath{+2.0}}
\expandafter\def\csname langci@mv.sft.change.copa.hi\endcsname{\ensuremath{+7.0}}
\expandafter\def\csname langci@mv.sft.change.copa.lo\endcsname{\ensuremath{-3.0}}
\expandafter\def\csname langci@mv.sft.change.copa.q\endcsname{0.667}
\expandafter\def\csname langci@mv.sft.change.csqa\endcsname{\ensuremath{+1.6}}
\expandafter\def\csname langci@mv.sft.change.csqa.hi\endcsname{\ensuremath{+3.9}}
\expandafter\def\csname langci@mv.sft.change.csqa.lo\endcsname{\ensuremath{-0.7}}
\expandafter\def\csname langci@mv.sft.change.csqa.q\endcsname{0.399}
\expandafter\def\csname langci@mv.sft.change.hellas\endcsname{\ensuremath{+1.8}}
\expandafter\def\csname langci@mv.sft.change.hellas.hi\endcsname{\ensuremath{+2.3}}
\expandafter\def\csname langci@mv.sft.change.hellas.lo\endcsname{\ensuremath{+1.3}}
\expandafter\def\csname langci@mv.sft.change.hellas.q\endcsname{0.007}
\expandafter\def\csname langci@mv.sft.change.lambada\endcsname{\ensuremath{+0.6}}
\expandafter\def\csname langci@mv.sft.change.lambada.hi\endcsname{\ensuremath{+1.3}}
\expandafter\def\csname langci@mv.sft.change.lambada.lo\endcsname{\ensuremath{-0.2}}
\expandafter\def\csname langci@mv.sft.change.lambada.q\endcsname{0.305}
\expandafter\def\csname langci@mv.sft.change.mmlu\endcsname{\ensuremath{+0.8}}
\expandafter\def\csname langci@mv.sft.change.mmlu.hi\endcsname{\ensuremath{+1.6}}
\expandafter\def\csname langci@mv.sft.change.mmlu.lo\endcsname{\ensuremath{+0.1}}
\expandafter\def\csname langci@mv.sft.change.mmlu.q\endcsname{0.078}
\expandafter\def\csname langci@mv.sft.change.obqa\endcsname{\ensuremath{+2.4}}
\expandafter\def\csname langci@mv.sft.change.obqa.hi\endcsname{\ensuremath{+4.2}}
\expandafter\def\csname langci@mv.sft.change.obqa.lo\endcsname{\ensuremath{+0.6}}
\expandafter\def\csname langci@mv.sft.change.obqa.q\endcsname{0.042}
\expandafter\def\csname langci@mv.sft.change.piqa\endcsname{\ensuremath{+0.1}}
\expandafter\def\csname langci@mv.sft.change.piqa.hi\endcsname{\ensuremath{+1.0}}
\expandafter\def\csname langci@mv.sft.change.piqa.lo\endcsname{\ensuremath{-0.8}}
\expandafter\def\csname langci@mv.sft.change.piqa.q\endcsname{0.887}
\expandafter\def\csname langci@mv.sft.change.winog\endcsname{\ensuremath{-0.5}}
\expandafter\def\csname langci@mv.sft.change.winog.hi\endcsname{\ensuremath{+1.6}}
\expandafter\def\csname langci@mv.sft.change.winog.lo\endcsname{\ensuremath{-2.6}}
\expandafter\def\csname langci@mv.sft.change.winog.q\endcsname{0.797}
\expandafter\def\csname langci@mv.sft.copa\endcsname{69.0}
\expandafter\def\csname langci@mv.sft.csqa\endcsname{50.4}
\expandafter\def\csname langci@mv.sft.hellas\endcsname{54.9}
\expandafter\def\csname langci@mv.sft.lambada\endcsname{50.0}
\expandafter\def\csname langci@mv.sft.mmlu\endcsname{41.9}
\expandafter\def\csname langci@mv.sft.obqa\endcsname{34.2}
\expandafter\def\csname langci@mv.sft.piqa\endcsname{69.9}
\expandafter\def\csname langci@mv.sft.winog\endcsname{57.5}
\expandafter\def\csname langci@nemotron.base.arc-c\endcsname{52.0}
\expandafter\def\csname langci@nemotron.base.arc-e\endcsname{80.7}
\expandafter\def\csname langci@nemotron.base.avg\endcsname{64.06}
\expandafter\def\csname langci@nemotron.base.boolq\endcsname{77.1}
\expandafter\def\csname langci@nemotron.base.change.arc-c\endcsname{\ensuremath{-0.3}}
\expandafter\def\csname langci@nemotron.base.change.arc-c.hi\endcsname{\ensuremath{+1.0}}
\expandafter\def\csname langci@nemotron.base.change.arc-c.lo\endcsname{\ensuremath{-1.7}}
\expandafter\def\csname langci@nemotron.base.change.arc-c.q\endcsname{0.967}
\expandafter\def\csname langci@nemotron.base.change.arc-e\endcsname{\ensuremath{-0.2}}
\expandafter\def\csname langci@nemotron.base.change.arc-e.hi\endcsname{\ensuremath{+0.6}}
\expandafter\def\csname langci@nemotron.base.change.arc-e.lo\endcsname{\ensuremath{-1.1}}
\expandafter\def\csname langci@nemotron.base.change.arc-e.q\endcsname{0.967}
\expandafter\def\csname langci@nemotron.base.change.avg\endcsname{\ensuremath{-0.11}}
\expandafter\def\csname langci@nemotron.base.change.avg.hi\endcsname{\ensuremath{+0.35}}
\expandafter\def\csname langci@nemotron.base.change.avg.lo\endcsname{\ensuremath{-0.56}}
\expandafter\def\csname langci@nemotron.base.change.avg.q\endcsname{0.751}
\expandafter\def\csname langci@nemotron.base.change.boolq\endcsname{\ensuremath{-0.3}}
\expandafter\def\csname langci@nemotron.base.change.boolq.hi\endcsname{\ensuremath{+1.1}}
\expandafter\def\csname langci@nemotron.base.change.boolq.lo\endcsname{\ensuremath{-1.7}}
\expandafter\def\csname langci@nemotron.base.change.boolq.q\endcsname{0.967}
\expandafter\def\csname langci@nemotron.base.change.copa\endcsname{\ensuremath{-2.0}}
\expandafter\def\csname langci@nemotron.base.change.copa.hi\endcsname{\ensuremath{+0.0}}
\expandafter\def\csname langci@nemotron.base.change.copa.lo\endcsname{\ensuremath{-5.0}}
\expandafter\def\csname langci@nemotron.base.change.copa.q\endcsname{0.573}
\expandafter\def\csname langci@nemotron.base.change.csqa\endcsname{\ensuremath{+2.0}}
\expandafter\def\csname langci@nemotron.base.change.csqa.hi\endcsname{\ensuremath{+4.6}}
\expandafter\def\csname langci@nemotron.base.change.csqa.lo\endcsname{\ensuremath{-0.5}}
\expandafter\def\csname langci@nemotron.base.change.csqa.q\endcsname{0.385}
\expandafter\def\csname langci@nemotron.base.change.hellas\endcsname{\ensuremath{-1.4}}
\expandafter\def\csname langci@nemotron.base.change.hellas.hi\endcsname{\ensuremath{-1.0}}
\expandafter\def\csname langci@nemotron.base.change.hellas.lo\endcsname{\ensuremath{-1.9}}
\expandafter\def\csname langci@nemotron.base.change.hellas.q\endcsname{0.003}
\expandafter\def\csname langci@nemotron.base.change.lambada\endcsname{\ensuremath{+2.1}}
\expandafter\def\csname langci@nemotron.base.change.lambada.hi\endcsname{\ensuremath{+2.9}}
\expandafter\def\csname langci@nemotron.base.change.lambada.lo\endcsname{\ensuremath{+1.2}}
\expandafter\def\csname langci@nemotron.base.change.lambada.q\endcsname{0.003}
\expandafter\def\csname langci@nemotron.base.change.mmlu\endcsname{\ensuremath{+0.1}}
\expandafter\def\csname langci@nemotron.base.change.mmlu.hi\endcsname{\ensuremath{+0.8}}
\expandafter\def\csname langci@nemotron.base.change.mmlu.lo\endcsname{\ensuremath{-0.6}}
\expandafter\def\csname langci@nemotron.base.change.mmlu.q\endcsname{1.000}
\expandafter\def\csname langci@nemotron.base.change.obqa\endcsname{\ensuremath{-0.2}}
\expandafter\def\csname langci@nemotron.base.change.obqa.hi\endcsname{\ensuremath{+2.0}}
\expandafter\def\csname langci@nemotron.base.change.obqa.lo\endcsname{\ensuremath{-2.2}}
\expandafter\def\csname langci@nemotron.base.change.obqa.q\endcsname{1.000}
\expandafter\def\csname langci@nemotron.base.change.piqa\endcsname{\ensuremath{-0.5}}
\expandafter\def\csname langci@nemotron.base.change.piqa.hi\endcsname{\ensuremath{+0.3}}
\expandafter\def\csname langci@nemotron.base.change.piqa.lo\endcsname{\ensuremath{-1.4}}
\expandafter\def\csname langci@nemotron.base.change.piqa.q\endcsname{0.484}
\expandafter\def\csname langci@nemotron.base.change.winog\endcsname{\ensuremath{-0.3}}
\expandafter\def\csname langci@nemotron.base.change.winog.hi\endcsname{\ensuremath{+1.0}}
\expandafter\def\csname langci@nemotron.base.change.winog.lo\endcsname{\ensuremath{-1.7}}
\expandafter\def\csname langci@nemotron.base.change.winog.q\endcsname{0.967}
\expandafter\def\csname langci@nemotron.base.copa\endcsname{83.0}
\expandafter\def\csname langci@nemotron.base.csqa\endcsname{50.6}
\expandafter\def\csname langci@nemotron.base.hellas\endcsname{70.0}
\expandafter\def\csname langci@nemotron.base.lambada\endcsname{60.1}
\expandafter\def\csname langci@nemotron.base.mmlu\endcsname{46.5}
\expandafter\def\csname langci@nemotron.base.obqa\endcsname{41.8}
\expandafter\def\csname langci@nemotron.base.piqa\endcsname{78.1}
\expandafter\def\csname langci@nemotron.base.winog\endcsname{64.6}
\expandafter\def\csname langci@nemotron.base4k.arc-c\endcsname{52.4}
\expandafter\def\csname langci@nemotron.base4k.arc-e\endcsname{80.9}
\expandafter\def\csname langci@nemotron.base4k.avg\endcsname{64.17}
\expandafter\def\csname langci@nemotron.base4k.boolq\endcsname{77.4}
\expandafter\def\csname langci@nemotron.base4k.copa\endcsname{85.0}
\expandafter\def\csname langci@nemotron.base4k.csqa\endcsname{48.6}
\expandafter\def\csname langci@nemotron.base4k.hellas\endcsname{71.5}
\expandafter\def\csname langci@nemotron.base4k.lambada\endcsname{58.0}
\expandafter\def\csname langci@nemotron.base4k.mmlu\endcsname{46.4}
\expandafter\def\csname langci@nemotron.base4k.obqa\endcsname{42.0}
\expandafter\def\csname langci@nemotron.base4k.piqa\endcsname{78.7}
\expandafter\def\csname langci@nemotron.base4k.winog\endcsname{65.0}
\expandafter\def\csname langci@nemotron.dpo-ot3.arc-c\endcsname{51.8}
\expandafter\def\csname langci@nemotron.dpo-ot3.arc-e\endcsname{80.7}
\expandafter\def\csname langci@nemotron.dpo-ot3.avg\endcsname{64.38}
\expandafter\def\csname langci@nemotron.dpo-ot3.boolq\endcsname{77.8}
\expandafter\def\csname langci@nemotron.dpo-ot3.change.arc-c\endcsname{\ensuremath{-0.3}}
\expandafter\def\csname langci@nemotron.dpo-ot3.change.arc-c.hi\endcsname{\ensuremath{+1.0}}
\expandafter\def\csname langci@nemotron.dpo-ot3.change.arc-c.lo\endcsname{\ensuremath{-1.5}}
\expandafter\def\csname langci@nemotron.dpo-ot3.change.arc-c.q\endcsname{0.967}
\expandafter\def\csname langci@nemotron.dpo-ot3.change.arc-e\endcsname{\ensuremath{+0.4}}
\expandafter\def\csname langci@nemotron.dpo-ot3.change.arc-e.hi\endcsname{\ensuremath{+1.1}}
\expandafter\def\csname langci@nemotron.dpo-ot3.change.arc-e.lo\endcsname{\ensuremath{-0.3}}
\expandafter\def\csname langci@nemotron.dpo-ot3.change.arc-e.q\endcsname{0.617}
\expandafter\def\csname langci@nemotron.dpo-ot3.change.avg\endcsname{\ensuremath{-0.16}}
\expandafter\def\csname langci@nemotron.dpo-ot3.change.avg.hi\endcsname{\ensuremath{+0.32}}
\expandafter\def\csname langci@nemotron.dpo-ot3.change.avg.lo\endcsname{\ensuremath{-0.67}}
\expandafter\def\csname langci@nemotron.dpo-ot3.change.avg.q\endcsname{0.699}
\expandafter\def\csname langci@nemotron.dpo-ot3.change.boolq\endcsname{\ensuremath{-0.2}}
\expandafter\def\csname langci@nemotron.dpo-ot3.change.boolq.hi\endcsname{\ensuremath{+0.6}}
\expandafter\def\csname langci@nemotron.dpo-ot3.change.boolq.lo\endcsname{\ensuremath{-1.1}}
\expandafter\def\csname langci@nemotron.dpo-ot3.change.boolq.q\endcsname{0.967}
\expandafter\def\csname langci@nemotron.dpo-ot3.change.copa\endcsname{\ensuremath{+1.0}}
\expandafter\def\csname langci@nemotron.dpo-ot3.change.copa.hi\endcsname{\ensuremath{+5.0}}
\expandafter\def\csname langci@nemotron.dpo-ot3.change.copa.lo\endcsname{\ensuremath{-3.0}}
\expandafter\def\csname langci@nemotron.dpo-ot3.change.copa.q\endcsname{1.000}
\expandafter\def\csname langci@nemotron.dpo-ot3.change.csqa\endcsname{\ensuremath{-0.7}}
\expandafter\def\csname langci@nemotron.dpo-ot3.change.csqa.hi\endcsname{\ensuremath{+0.7}}
\expandafter\def\csname langci@nemotron.dpo-ot3.change.csqa.lo\endcsname{\ensuremath{-2.3}}
\expandafter\def\csname langci@nemotron.dpo-ot3.change.csqa.q\endcsname{0.680}
\expandafter\def\csname langci@nemotron.dpo-ot3.change.hellas\endcsname{\ensuremath{-0.2}}
\expandafter\def\csname langci@nemotron.dpo-ot3.change.hellas.hi\endcsname{\ensuremath{+0.1}}
\expandafter\def\csname langci@nemotron.dpo-ot3.change.hellas.lo\endcsname{\ensuremath{-0.6}}
\expandafter\def\csname langci@nemotron.dpo-ot3.change.hellas.q\endcsname{0.484}
\expandafter\def\csname langci@nemotron.dpo-ot3.change.lambada\endcsname{\ensuremath{-3.3}}
\expandafter\def\csname langci@nemotron.dpo-ot3.change.lambada.hi\endcsname{\ensuremath{-2.6}}
\expandafter\def\csname langci@nemotron.dpo-ot3.change.lambada.lo\endcsname{\ensuremath{-4.0}}
\expandafter\def\csname langci@nemotron.dpo-ot3.change.lambada.q\endcsname{0.003}
\expandafter\def\csname langci@nemotron.dpo-ot3.change.mmlu\endcsname{\ensuremath{-1.3}}
\expandafter\def\csname langci@nemotron.dpo-ot3.change.mmlu.hi\endcsname{\ensuremath{-0.8}}
\expandafter\def\csname langci@nemotron.dpo-ot3.change.mmlu.lo\endcsname{\ensuremath{-1.8}}
\expandafter\def\csname langci@nemotron.dpo-ot3.change.mmlu.q\endcsname{0.003}
\expandafter\def\csname langci@nemotron.dpo-ot3.change.obqa\endcsname{\ensuremath{+1.6}}
\expandafter\def\csname langci@nemotron.dpo-ot3.change.obqa.hi\endcsname{\ensuremath{+3.0}}
\expandafter\def\csname langci@nemotron.dpo-ot3.change.obqa.lo\endcsname{\ensuremath{+0.2}}
\expandafter\def\csname langci@nemotron.dpo-ot3.change.obqa.q\endcsname{0.183}
\expandafter\def\csname langci@nemotron.dpo-ot3.change.piqa\endcsname{\ensuremath{+0.6}}
\expandafter\def\csname langci@nemotron.dpo-ot3.change.piqa.hi\endcsname{\ensuremath{+1.4}}
\expandafter\def\csname langci@nemotron.dpo-ot3.change.piqa.lo\endcsname{\ensuremath{-0.2}}
\expandafter\def\csname langci@nemotron.dpo-ot3.change.piqa.q\endcsname{0.385}
\expandafter\def\csname langci@nemotron.dpo-ot3.change.winog\endcsname{\ensuremath{+0.6}}
\expandafter\def\csname langci@nemotron.dpo-ot3.change.winog.hi\endcsname{\ensuremath{+2.0}}
\expandafter\def\csname langci@nemotron.dpo-ot3.change.winog.lo\endcsname{\ensuremath{-0.6}}
\expandafter\def\csname langci@nemotron.dpo-ot3.change.winog.q\endcsname{0.680}
\expandafter\def\csname langci@nemotron.dpo-ot3.copa\endcsname{84.0}
\expandafter\def\csname langci@nemotron.dpo-ot3.csqa\endcsname{51.9}
\expandafter\def\csname langci@nemotron.dpo-ot3.from-base.arc-c\endcsname{\ensuremath{-0.3}}
\expandafter\def\csname langci@nemotron.dpo-ot3.from-base.arc-c.hi\endcsname{\ensuremath{+1.2}}
\expandafter\def\csname langci@nemotron.dpo-ot3.from-base.arc-c.lo\endcsname{\ensuremath{-1.6}}
\expandafter\def\csname langci@nemotron.dpo-ot3.from-base.arc-c.q\endcsname{0.967}
\expandafter\def\csname langci@nemotron.dpo-ot3.from-base.arc-e\endcsname{\ensuremath{+0.0}}
\expandafter\def\csname langci@nemotron.dpo-ot3.from-base.arc-e.hi\endcsname{\ensuremath{+0.8}}
\expandafter\def\csname langci@nemotron.dpo-ot3.from-base.arc-e.lo\endcsname{\ensuremath{-0.8}}
\expandafter\def\csname langci@nemotron.dpo-ot3.from-base.arc-e.q\endcsname{1.000}
\expandafter\def\csname langci@nemotron.dpo-ot3.from-base.avg\endcsname{\ensuremath{+0.32}}
\expandafter\def\csname langci@nemotron.dpo-ot3.from-base.avg.hi\endcsname{\ensuremath{+0.90}}
\expandafter\def\csname langci@nemotron.dpo-ot3.from-base.avg.lo\endcsname{\ensuremath{-0.24}}
\expandafter\def\csname langci@nemotron.dpo-ot3.from-base.avg.q\endcsname{0.479}
\expandafter\def\csname langci@nemotron.dpo-ot3.from-base.boolq\endcsname{\ensuremath{+0.7}}
\expandafter\def\csname langci@nemotron.dpo-ot3.from-base.boolq.hi\endcsname{\ensuremath{+1.7}}
\expandafter\def\csname langci@nemotron.dpo-ot3.from-base.boolq.lo\endcsname{\ensuremath{-0.3}}
\expandafter\def\csname langci@nemotron.dpo-ot3.from-base.boolq.q\endcsname{0.484}
\expandafter\def\csname langci@nemotron.dpo-ot3.from-base.copa\endcsname{\ensuremath{+1.0}}
\expandafter\def\csname langci@nemotron.dpo-ot3.from-base.copa.hi\endcsname{\ensuremath{+6.0}}
\expandafter\def\csname langci@nemotron.dpo-ot3.from-base.copa.lo\endcsname{\ensuremath{-4.0}}
\expandafter\def\csname langci@nemotron.dpo-ot3.from-base.copa.q\endcsname{1.000}
\expandafter\def\csname langci@nemotron.dpo-ot3.from-base.csqa\endcsname{\ensuremath{+1.3}}
\expandafter\def\csname langci@nemotron.dpo-ot3.from-base.csqa.hi\endcsname{\ensuremath{+3.4}}
\expandafter\def\csname langci@nemotron.dpo-ot3.from-base.csqa.lo\endcsname{\ensuremath{-1.0}}
\expandafter\def\csname langci@nemotron.dpo-ot3.from-base.csqa.q\endcsname{0.573}
\expandafter\def\csname langci@nemotron.dpo-ot3.from-base.hellas\endcsname{\ensuremath{+2.0}}
\expandafter\def\csname langci@nemotron.dpo-ot3.from-base.hellas.hi\endcsname{\ensuremath{+2.5}}
\expandafter\def\csname langci@nemotron.dpo-ot3.from-base.hellas.lo\endcsname{\ensuremath{+1.6}}
\expandafter\def\csname langci@nemotron.dpo-ot3.from-base.hellas.q\endcsname{0.003}
\expandafter\def\csname langci@nemotron.dpo-ot3.from-base.lambada\endcsname{\ensuremath{-2.8}}
\expandafter\def\csname langci@nemotron.dpo-ot3.from-base.lambada.hi\endcsname{\ensuremath{-2.0}}
\expandafter\def\csname langci@nemotron.dpo-ot3.from-base.lambada.lo\endcsname{\ensuremath{-3.7}}
\expandafter\def\csname langci@nemotron.dpo-ot3.from-base.lambada.q\endcsname{0.003}
\expandafter\def\csname langci@nemotron.dpo-ot3.from-base.mmlu\endcsname{\ensuremath{-1.1}}
\expandafter\def\csname langci@nemotron.dpo-ot3.from-base.mmlu.hi\endcsname{\ensuremath{-0.3}}
\expandafter\def\csname langci@nemotron.dpo-ot3.from-base.mmlu.lo\endcsname{\ensuremath{-1.7}}
\expandafter\def\csname langci@nemotron.dpo-ot3.from-base.mmlu.q\endcsname{0.044}
\expandafter\def\csname langci@nemotron.dpo-ot3.from-base.obqa\endcsname{\ensuremath{+1.2}}
\expandafter\def\csname langci@nemotron.dpo-ot3.from-base.obqa.hi\endcsname{\ensuremath{+2.8}}
\expandafter\def\csname langci@nemotron.dpo-ot3.from-base.obqa.lo\endcsname{\ensuremath{-0.4}}
\expandafter\def\csname langci@nemotron.dpo-ot3.from-base.obqa.q\endcsname{0.484}
\expandafter\def\csname langci@nemotron.dpo-ot3.from-base.piqa\endcsname{\ensuremath{+0.7}}
\expandafter\def\csname langci@nemotron.dpo-ot3.from-base.piqa.hi\endcsname{\ensuremath{+1.5}}
\expandafter\def\csname langci@nemotron.dpo-ot3.from-base.piqa.lo\endcsname{\ensuremath{-0.2}}
\expandafter\def\csname langci@nemotron.dpo-ot3.from-base.piqa.q\endcsname{0.417}
\expandafter\def\csname langci@nemotron.dpo-ot3.from-base.winog\endcsname{\ensuremath{+0.8}}
\expandafter\def\csname langci@nemotron.dpo-ot3.from-base.winog.hi\endcsname{\ensuremath{+2.5}}
\expandafter\def\csname langci@nemotron.dpo-ot3.from-base.winog.lo\endcsname{\ensuremath{-0.9}}
\expandafter\def\csname langci@nemotron.dpo-ot3.from-base.winog.q\endcsname{0.680}
\expandafter\def\csname langci@nemotron.dpo-ot3.hellas\endcsname{72.0}
\expandafter\def\csname langci@nemotron.dpo-ot3.lambada\endcsname{57.2}
\expandafter\def\csname langci@nemotron.dpo-ot3.mmlu\endcsname{45.5}
\expandafter\def\csname langci@nemotron.dpo-ot3.obqa\endcsname{43.0}
\expandafter\def\csname langci@nemotron.dpo-ot3.piqa\endcsname{78.8}
\expandafter\def\csname langci@nemotron.dpo-ot3.winog\endcsname{65.4}
\expandafter\def\csname langci@nemotron.dpo.arc-c\endcsname{52.0}
\expandafter\def\csname langci@nemotron.dpo.arc-e\endcsname{80.3}
\expandafter\def\csname langci@nemotron.dpo.avg\endcsname{64.54}
\expandafter\def\csname langci@nemotron.dpo.boolq\endcsname{78.0}
\expandafter\def\csname langci@nemotron.dpo.change.arc-c\endcsname{\ensuremath{+0.1}}
\expandafter\def\csname langci@nemotron.dpo.change.arc-c.hi\endcsname{\ensuremath{+0.6}}
\expandafter\def\csname langci@nemotron.dpo.change.arc-c.lo\endcsname{\ensuremath{-0.4}}
\expandafter\def\csname langci@nemotron.dpo.change.arc-c.q\endcsname{1.000}
\expandafter\def\csname langci@nemotron.dpo.change.arc-e\endcsname{\ensuremath{+0.3}}
\expandafter\def\csname langci@nemotron.dpo.change.arc-e.hi\endcsname{\ensuremath{+0.6}}
\expandafter\def\csname langci@nemotron.dpo.change.arc-e.lo\endcsname{\ensuremath{+0.1}}
\expandafter\def\csname langci@nemotron.dpo.change.arc-e.q\endcsname{0.137}
\expandafter\def\csname langci@nemotron.dpo.change.avg\endcsname{\ensuremath{+0.17}}
\expandafter\def\csname langci@nemotron.dpo.change.avg.hi\endcsname{\ensuremath{+0.30}}
\expandafter\def\csname langci@nemotron.dpo.change.avg.lo\endcsname{\ensuremath{+0.04}}
\expandafter\def\csname langci@nemotron.dpo.change.avg.q\endcsname{0.068}
\expandafter\def\csname langci@nemotron.dpo.change.boolq\endcsname{\ensuremath{+0.0}}
\expandafter\def\csname langci@nemotron.dpo.change.boolq.hi\endcsname{\ensuremath{+0.2}}
\expandafter\def\csname langci@nemotron.dpo.change.boolq.lo\endcsname{\ensuremath{-0.3}}
\expandafter\def\csname langci@nemotron.dpo.change.boolq.q\endcsname{1.000}
\expandafter\def\csname langci@nemotron.dpo.change.copa\endcsname{\ensuremath{+0.0}}
\expandafter\def\csname langci@nemotron.dpo.change.copa.hi\endcsname{\ensuremath{+0.0}}
\expandafter\def\csname langci@nemotron.dpo.change.copa.lo\endcsname{\ensuremath{+0.0}}
\expandafter\def\csname langci@nemotron.dpo.change.copa.q\endcsname{1.000}
\expandafter\def\csname langci@nemotron.dpo.change.csqa\endcsname{\ensuremath{+0.5}}
\expandafter\def\csname langci@nemotron.dpo.change.csqa.hi\endcsname{\ensuremath{+1.2}}
\expandafter\def\csname langci@nemotron.dpo.change.csqa.lo\endcsname{\ensuremath{-0.2}}
\expandafter\def\csname langci@nemotron.dpo.change.csqa.q\endcsname{0.518}
\expandafter\def\csname langci@nemotron.dpo.change.hellas\endcsname{\ensuremath{+0.3}}
\expandafter\def\csname langci@nemotron.dpo.change.hellas.hi\endcsname{\ensuremath{+0.5}}
\expandafter\def\csname langci@nemotron.dpo.change.hellas.lo\endcsname{\ensuremath{+0.2}}
\expandafter\def\csname langci@nemotron.dpo.change.hellas.q\endcsname{0.003}
\expandafter\def\csname langci@nemotron.dpo.change.lambada\endcsname{\ensuremath{+0.3}}
\expandafter\def\csname langci@nemotron.dpo.change.lambada.hi\endcsname{\ensuremath{+0.6}}
\expandafter\def\csname langci@nemotron.dpo.change.lambada.lo\endcsname{\ensuremath{+0.1}}
\expandafter\def\csname langci@nemotron.dpo.change.lambada.q\endcsname{0.058}
\expandafter\def\csname langci@nemotron.dpo.change.mmlu\endcsname{\ensuremath{+0.0}}
\expandafter\def\csname langci@nemotron.dpo.change.mmlu.hi\endcsname{\ensuremath{+0.3}}
\expandafter\def\csname langci@nemotron.dpo.change.mmlu.lo\endcsname{\ensuremath{-0.3}}
\expandafter\def\csname langci@nemotron.dpo.change.mmlu.q\endcsname{1.000}
\expandafter\def\csname langci@nemotron.dpo.change.obqa\endcsname{\ensuremath{+0.0}}
\expandafter\def\csname langci@nemotron.dpo.change.obqa.hi\endcsname{\ensuremath{+0.6}}
\expandafter\def\csname langci@nemotron.dpo.change.obqa.lo\endcsname{\ensuremath{-0.6}}
\expandafter\def\csname langci@nemotron.dpo.change.obqa.q\endcsname{1.000}
\expandafter\def\csname langci@nemotron.dpo.change.piqa\endcsname{\ensuremath{-0.3}}
\expandafter\def\csname langci@nemotron.dpo.change.piqa.hi\endcsname{\ensuremath{+0.1}}
\expandafter\def\csname langci@nemotron.dpo.change.piqa.lo\endcsname{\ensuremath{-0.6}}
\expandafter\def\csname langci@nemotron.dpo.change.piqa.q\endcsname{0.385}
\expandafter\def\csname langci@nemotron.dpo.change.winog\endcsname{\ensuremath{+0.6}}
\expandafter\def\csname langci@nemotron.dpo.change.winog.hi\endcsname{\ensuremath{+1.4}}
\expandafter\def\csname langci@nemotron.dpo.change.winog.lo\endcsname{\ensuremath{-0.3}}
\expandafter\def\csname langci@nemotron.dpo.change.winog.q\endcsname{0.560}
\expandafter\def\csname langci@nemotron.dpo.copa\endcsname{83.0}
\expandafter\def\csname langci@nemotron.dpo.csqa\endcsname{52.7}
\expandafter\def\csname langci@nemotron.dpo.from-base.arc-c\endcsname{\ensuremath{+0.0}}
\expandafter\def\csname langci@nemotron.dpo.from-base.arc-c.hi\endcsname{\ensuremath{+1.3}}
\expandafter\def\csname langci@nemotron.dpo.from-base.arc-c.lo\endcsname{\ensuremath{-1.4}}
\expandafter\def\csname langci@nemotron.dpo.from-base.arc-c.q\endcsname{1.000}
\expandafter\def\csname langci@nemotron.dpo.from-base.arc-e\endcsname{\ensuremath{-0.4}}
\expandafter\def\csname langci@nemotron.dpo.from-base.arc-e.hi\endcsname{\ensuremath{+0.4}}
\expandafter\def\csname langci@nemotron.dpo.from-base.arc-e.lo\endcsname{\ensuremath{-1.2}}
\expandafter\def\csname langci@nemotron.dpo.from-base.arc-e.q\endcsname{0.635}
\expandafter\def\csname langci@nemotron.dpo.from-base.avg\endcsname{\ensuremath{+0.48}}
\expandafter\def\csname langci@nemotron.dpo.from-base.avg.hi\endcsname{\ensuremath{+0.97}}
\expandafter\def\csname langci@nemotron.dpo.from-base.avg.lo\endcsname{\ensuremath{-0.01}}
\expandafter\def\csname langci@nemotron.dpo.from-base.avg.q\endcsname{0.230}
\expandafter\def\csname langci@nemotron.dpo.from-base.boolq\endcsname{\ensuremath{+0.9}}
\expandafter\def\csname langci@nemotron.dpo.from-base.boolq.hi\endcsname{\ensuremath{+2.0}}
\expandafter\def\csname langci@nemotron.dpo.from-base.boolq.lo\endcsname{\ensuremath{-0.2}}
\expandafter\def\csname langci@nemotron.dpo.from-base.boolq.q\endcsname{0.385}
\expandafter\def\csname langci@nemotron.dpo.from-base.copa\endcsname{\ensuremath{+0.0}}
\expandafter\def\csname langci@nemotron.dpo.from-base.copa.hi\endcsname{\ensuremath{+4.0}}
\expandafter\def\csname langci@nemotron.dpo.from-base.copa.lo\endcsname{\ensuremath{-4.0}}
\expandafter\def\csname langci@nemotron.dpo.from-base.copa.q\endcsname{1.000}
\expandafter\def\csname langci@nemotron.dpo.from-base.csqa\endcsname{\ensuremath{+2.0}}
\expandafter\def\csname langci@nemotron.dpo.from-base.csqa.hi\endcsname{\ensuremath{+4.2}}
\expandafter\def\csname langci@nemotron.dpo.from-base.csqa.lo\endcsname{\ensuremath{-0.2}}
\expandafter\def\csname langci@nemotron.dpo.from-base.csqa.q\endcsname{0.290}
\expandafter\def\csname langci@nemotron.dpo.from-base.hellas\endcsname{\ensuremath{+2.3}}
\expandafter\def\csname langci@nemotron.dpo.from-base.hellas.hi\endcsname{\ensuremath{+2.7}}
\expandafter\def\csname langci@nemotron.dpo.from-base.hellas.lo\endcsname{\ensuremath{+1.8}}
\expandafter\def\csname langci@nemotron.dpo.from-base.hellas.q\endcsname{0.003}
\expandafter\def\csname langci@nemotron.dpo.from-base.lambada\endcsname{\ensuremath{+0.4}}
\expandafter\def\csname langci@nemotron.dpo.from-base.lambada.hi\endcsname{\ensuremath{+1.1}}
\expandafter\def\csname langci@nemotron.dpo.from-base.lambada.lo\endcsname{\ensuremath{-0.3}}
\expandafter\def\csname langci@nemotron.dpo.from-base.lambada.q\endcsname{0.543}
\expandafter\def\csname langci@nemotron.dpo.from-base.mmlu\endcsname{\ensuremath{+0.2}}
\expandafter\def\csname langci@nemotron.dpo.from-base.mmlu.hi\endcsname{\ensuremath{+0.9}}
\expandafter\def\csname langci@nemotron.dpo.from-base.mmlu.lo\endcsname{\ensuremath{-0.4}}
\expandafter\def\csname langci@nemotron.dpo.from-base.mmlu.q\endcsname{0.935}
\expandafter\def\csname langci@nemotron.dpo.from-base.obqa\endcsname{\ensuremath{-0.4}}
\expandafter\def\csname langci@nemotron.dpo.from-base.obqa.hi\endcsname{\ensuremath{+1.0}}
\expandafter\def\csname langci@nemotron.dpo.from-base.obqa.lo\endcsname{\ensuremath{-1.6}}
\expandafter\def\csname langci@nemotron.dpo.from-base.obqa.q\endcsname{0.967}
\expandafter\def\csname langci@nemotron.dpo.from-base.piqa\endcsname{\ensuremath{+0.1}}
\expandafter\def\csname langci@nemotron.dpo.from-base.piqa.hi\endcsname{\ensuremath{+0.8}}
\expandafter\def\csname langci@nemotron.dpo.from-base.piqa.lo\endcsname{\ensuremath{-0.7}}
\expandafter\def\csname langci@nemotron.dpo.from-base.piqa.q\endcsname{1.000}
\expandafter\def\csname langci@nemotron.dpo.from-base.winog\endcsname{\ensuremath{+0.2}}
\expandafter\def\csname langci@nemotron.dpo.from-base.winog.hi\endcsname{\ensuremath{+1.6}}
\expandafter\def\csname langci@nemotron.dpo.from-base.winog.lo\endcsname{\ensuremath{-1.3}}
\expandafter\def\csname langci@nemotron.dpo.from-base.winog.q\endcsname{1.000}
\expandafter\def\csname langci@nemotron.dpo.hellas\endcsname{72.3}
\expandafter\def\csname langci@nemotron.dpo.lambada\endcsname{60.5}
\expandafter\def\csname langci@nemotron.dpo.mmlu\endcsname{46.7}
\expandafter\def\csname langci@nemotron.dpo.obqa\endcsname{41.4}
\expandafter\def\csname langci@nemotron.dpo.piqa\endcsname{78.2}
\expandafter\def\csname langci@nemotron.dpo.winog\endcsname{64.8}
\expandafter\def\csname langci@nemotron.sft-ot3.arc-c\endcsname{51.6}
\expandafter\def\csname langci@nemotron.sft-ot3.arc-e\endcsname{80.7}
\expandafter\def\csname langci@nemotron.sft-ot3.avg\endcsname{64.37}
\expandafter\def\csname langci@nemotron.sft-ot3.boolq\endcsname{77.9}
\expandafter\def\csname langci@nemotron.sft-ot3.change.arc-c\endcsname{\ensuremath{-0.3}}
\expandafter\def\csname langci@nemotron.sft-ot3.change.arc-c.hi\endcsname{\ensuremath{+0.8}}
\expandafter\def\csname langci@nemotron.sft-ot3.change.arc-c.lo\endcsname{\ensuremath{-1.5}}
\expandafter\def\csname langci@nemotron.sft-ot3.change.arc-c.q\endcsname{0.959}
\expandafter\def\csname langci@nemotron.sft-ot3.change.arc-e\endcsname{\ensuremath{+0.8}}
\expandafter\def\csname langci@nemotron.sft-ot3.change.arc-e.hi\endcsname{\ensuremath{+1.4}}
\expandafter\def\csname langci@nemotron.sft-ot3.change.arc-e.lo\endcsname{\ensuremath{+0.0}}
\expandafter\def\csname langci@nemotron.sft-ot3.change.arc-e.q\endcsname{0.235}
\expandafter\def\csname langci@nemotron.sft-ot3.change.avg\endcsname{\ensuremath{+0.00}}
\expandafter\def\csname langci@nemotron.sft-ot3.change.avg.hi\endcsname{\ensuremath{+0.48}}
\expandafter\def\csname langci@nemotron.sft-ot3.change.avg.lo\endcsname{\ensuremath{-0.48}}
\expandafter\def\csname langci@nemotron.sft-ot3.change.avg.q\endcsname{0.964}
\expandafter\def\csname langci@nemotron.sft-ot3.change.boolq\endcsname{\ensuremath{-0.2}}
\expandafter\def\csname langci@nemotron.sft-ot3.change.boolq.hi\endcsname{\ensuremath{+0.7}}
\expandafter\def\csname langci@nemotron.sft-ot3.change.boolq.lo\endcsname{\ensuremath{-1.0}}
\expandafter\def\csname langci@nemotron.sft-ot3.change.boolq.q\endcsname{0.967}
\expandafter\def\csname langci@nemotron.sft-ot3.change.copa\endcsname{\ensuremath{+1.0}}
\expandafter\def\csname langci@nemotron.sft-ot3.change.copa.hi\endcsname{\ensuremath{+5.0}}
\expandafter\def\csname langci@nemotron.sft-ot3.change.copa.lo\endcsname{\ensuremath{-3.0}}
\expandafter\def\csname langci@nemotron.sft-ot3.change.copa.q\endcsname{1.000}
\expandafter\def\csname langci@nemotron.sft-ot3.change.csqa\endcsname{\ensuremath{+0.0}}
\expandafter\def\csname langci@nemotron.sft-ot3.change.csqa.hi\endcsname{\ensuremath{+1.6}}
\expandafter\def\csname langci@nemotron.sft-ot3.change.csqa.lo\endcsname{\ensuremath{-1.6}}
\expandafter\def\csname langci@nemotron.sft-ot3.change.csqa.q\endcsname{1.000}
\expandafter\def\csname langci@nemotron.sft-ot3.change.hellas\endcsname{\ensuremath{+0.1}}
\expandafter\def\csname langci@nemotron.sft-ot3.change.hellas.hi\endcsname{\ensuremath{+0.4}}
\expandafter\def\csname langci@nemotron.sft-ot3.change.hellas.lo\endcsname{\ensuremath{-0.3}}
\expandafter\def\csname langci@nemotron.sft-ot3.change.hellas.q\endcsname{0.946}
\expandafter\def\csname langci@nemotron.sft-ot3.change.lambada\endcsname{\ensuremath{-3.0}}
\expandafter\def\csname langci@nemotron.sft-ot3.change.lambada.hi\endcsname{\ensuremath{-2.3}}
\expandafter\def\csname langci@nemotron.sft-ot3.change.lambada.lo\endcsname{\ensuremath{-3.7}}
\expandafter\def\csname langci@nemotron.sft-ot3.change.lambada.q\endcsname{0.003}
\expandafter\def\csname langci@nemotron.sft-ot3.change.mmlu\endcsname{\ensuremath{-1.3}}
\expandafter\def\csname langci@nemotron.sft-ot3.change.mmlu.hi\endcsname{\ensuremath{-0.8}}
\expandafter\def\csname langci@nemotron.sft-ot3.change.mmlu.lo\endcsname{\ensuremath{-1.8}}
\expandafter\def\csname langci@nemotron.sft-ot3.change.mmlu.q\endcsname{0.003}
\expandafter\def\csname langci@nemotron.sft-ot3.change.obqa\endcsname{\ensuremath{+1.6}}
\expandafter\def\csname langci@nemotron.sft-ot3.change.obqa.hi\endcsname{\ensuremath{+3.2}}
\expandafter\def\csname langci@nemotron.sft-ot3.change.obqa.lo\endcsname{\ensuremath{+0.2}}
\expandafter\def\csname langci@nemotron.sft-ot3.change.obqa.q\endcsname{0.169}
\expandafter\def\csname langci@nemotron.sft-ot3.change.piqa\endcsname{\ensuremath{+0.2}}
\expandafter\def\csname langci@nemotron.sft-ot3.change.piqa.hi\endcsname{\ensuremath{+1.0}}
\expandafter\def\csname langci@nemotron.sft-ot3.change.piqa.lo\endcsname{\ensuremath{-0.6}}
\expandafter\def\csname langci@nemotron.sft-ot3.change.piqa.q\endcsname{0.967}
\expandafter\def\csname langci@nemotron.sft-ot3.change.winog\endcsname{\ensuremath{+1.2}}
\expandafter\def\csname langci@nemotron.sft-ot3.change.winog.hi\endcsname{\ensuremath{+2.4}}
\expandafter\def\csname langci@nemotron.sft-ot3.change.winog.lo\endcsname{\ensuremath{-0.1}}
\expandafter\def\csname langci@nemotron.sft-ot3.change.winog.q\endcsname{0.335}
\expandafter\def\csname langci@nemotron.sft-ot3.copa\endcsname{84.0}
\expandafter\def\csname langci@nemotron.sft-ot3.csqa\endcsname{52.2}
\expandafter\def\csname langci@nemotron.sft-ot3.from-base.arc-c\endcsname{\ensuremath{-0.4}}
\expandafter\def\csname langci@nemotron.sft-ot3.from-base.arc-c.hi\endcsname{\ensuremath{+0.9}}
\expandafter\def\csname langci@nemotron.sft-ot3.from-base.arc-c.lo\endcsname{\ensuremath{-1.8}}
\expandafter\def\csname langci@nemotron.sft-ot3.from-base.arc-c.q\endcsname{0.946}
\expandafter\def\csname langci@nemotron.sft-ot3.from-base.arc-e\endcsname{\ensuremath{+0.0}}
\expandafter\def\csname langci@nemotron.sft-ot3.from-base.arc-e.hi\endcsname{\ensuremath{+0.8}}
\expandafter\def\csname langci@nemotron.sft-ot3.from-base.arc-e.lo\endcsname{\ensuremath{-0.8}}
\expandafter\def\csname langci@nemotron.sft-ot3.from-base.arc-e.q\endcsname{1.000}
\expandafter\def\csname langci@nemotron.sft-ot3.from-base.avg\endcsname{\ensuremath{+0.31}}
\expandafter\def\csname langci@nemotron.sft-ot3.from-base.avg.hi\endcsname{\ensuremath{+0.89}}
\expandafter\def\csname langci@nemotron.sft-ot3.from-base.avg.lo\endcsname{\ensuremath{-0.25}}
\expandafter\def\csname langci@nemotron.sft-ot3.from-base.avg.q\endcsname{0.479}
\expandafter\def\csname langci@nemotron.sft-ot3.from-base.boolq\endcsname{\ensuremath{+0.8}}
\expandafter\def\csname langci@nemotron.sft-ot3.from-base.boolq.hi\endcsname{\ensuremath{+1.9}}
\expandafter\def\csname langci@nemotron.sft-ot3.from-base.boolq.lo\endcsname{\ensuremath{-0.3}}
\expandafter\def\csname langci@nemotron.sft-ot3.from-base.boolq.q\endcsname{0.477}
\expandafter\def\csname langci@nemotron.sft-ot3.from-base.copa\endcsname{\ensuremath{+1.0}}
\expandafter\def\csname langci@nemotron.sft-ot3.from-base.copa.hi\endcsname{\ensuremath{+6.0}}
\expandafter\def\csname langci@nemotron.sft-ot3.from-base.copa.lo\endcsname{\ensuremath{-4.0}}
\expandafter\def\csname langci@nemotron.sft-ot3.from-base.copa.q\endcsname{1.000}
\expandafter\def\csname langci@nemotron.sft-ot3.from-base.csqa\endcsname{\ensuremath{+1.6}}
\expandafter\def\csname langci@nemotron.sft-ot3.from-base.csqa.hi\endcsname{\ensuremath{+3.7}}
\expandafter\def\csname langci@nemotron.sft-ot3.from-base.csqa.lo\endcsname{\ensuremath{-0.8}}
\expandafter\def\csname langci@nemotron.sft-ot3.from-base.csqa.q\endcsname{0.484}
\expandafter\def\csname langci@nemotron.sft-ot3.from-base.hellas\endcsname{\ensuremath{+2.0}}
\expandafter\def\csname langci@nemotron.sft-ot3.from-base.hellas.hi\endcsname{\ensuremath{+2.5}}
\expandafter\def\csname langci@nemotron.sft-ot3.from-base.hellas.lo\endcsname{\ensuremath{+1.6}}
\expandafter\def\csname langci@nemotron.sft-ot3.from-base.hellas.q\endcsname{0.003}
\expandafter\def\csname langci@nemotron.sft-ot3.from-base.lambada\endcsname{\ensuremath{-2.9}}
\expandafter\def\csname langci@nemotron.sft-ot3.from-base.lambada.hi\endcsname{\ensuremath{-2.1}}
\expandafter\def\csname langci@nemotron.sft-ot3.from-base.lambada.lo\endcsname{\ensuremath{-3.7}}
\expandafter\def\csname langci@nemotron.sft-ot3.from-base.lambada.q\endcsname{0.003}
\expandafter\def\csname langci@nemotron.sft-ot3.from-base.mmlu\endcsname{\ensuremath{-1.1}}
\expandafter\def\csname langci@nemotron.sft-ot3.from-base.mmlu.hi\endcsname{\ensuremath{-0.4}}
\expandafter\def\csname langci@nemotron.sft-ot3.from-base.mmlu.lo\endcsname{\ensuremath{-1.8}}
\expandafter\def\csname langci@nemotron.sft-ot3.from-base.mmlu.q\endcsname{0.041}
\expandafter\def\csname langci@nemotron.sft-ot3.from-base.obqa\endcsname{\ensuremath{+1.2}}
\expandafter\def\csname langci@nemotron.sft-ot3.from-base.obqa.hi\endcsname{\ensuremath{+2.8}}
\expandafter\def\csname langci@nemotron.sft-ot3.from-base.obqa.lo\endcsname{\ensuremath{-0.4}}
\expandafter\def\csname langci@nemotron.sft-ot3.from-base.obqa.q\endcsname{0.484}
\expandafter\def\csname langci@nemotron.sft-ot3.from-base.piqa\endcsname{\ensuremath{+0.5}}
\expandafter\def\csname langci@nemotron.sft-ot3.from-base.piqa.hi\endcsname{\ensuremath{+1.4}}
\expandafter\def\csname langci@nemotron.sft-ot3.from-base.piqa.lo\endcsname{\ensuremath{-0.4}}
\expandafter\def\csname langci@nemotron.sft-ot3.from-base.piqa.q\endcsname{0.617}
\expandafter\def\csname langci@nemotron.sft-ot3.from-base.winog\endcsname{\ensuremath{+0.8}}
\expandafter\def\csname langci@nemotron.sft-ot3.from-base.winog.hi\endcsname{\ensuremath{+2.4}}
\expandafter\def\csname langci@nemotron.sft-ot3.from-base.winog.lo\endcsname{\ensuremath{-0.9}}
\expandafter\def\csname langci@nemotron.sft-ot3.from-base.winog.q\endcsname{0.680}
\expandafter\def\csname langci@nemotron.sft-ot3.hellas\endcsname{72.0}
\expandafter\def\csname langci@nemotron.sft-ot3.lambada\endcsname{57.2}
\expandafter\def\csname langci@nemotron.sft-ot3.mmlu\endcsname{45.5}
\expandafter\def\csname langci@nemotron.sft-ot3.obqa\endcsname{43.0}
\expandafter\def\csname langci@nemotron.sft-ot3.piqa\endcsname{78.6}
\expandafter\def\csname langci@nemotron.sft-ot3.winog\endcsname{65.4}
\expandafter\def\csname langci@nemotron.sft.arc-c\endcsname{52.0}
\expandafter\def\csname langci@nemotron.sft.arc-e\endcsname{80.0}
\expandafter\def\csname langci@nemotron.sft.avg\endcsname{64.38}
\expandafter\def\csname langci@nemotron.sft.boolq\endcsname{78.1}
\expandafter\def\csname langci@nemotron.sft.change.arc-c\endcsname{\ensuremath{-0.1}}
\expandafter\def\csname langci@nemotron.sft.change.arc-c.hi\endcsname{\ensuremath{+1.3}}
\expandafter\def\csname langci@nemotron.sft.change.arc-c.lo\endcsname{\ensuremath{-1.4}}
\expandafter\def\csname langci@nemotron.sft.change.arc-c.q\endcsname{1.000}
\expandafter\def\csname langci@nemotron.sft.change.arc-e\endcsname{\ensuremath{-0.8}}
\expandafter\def\csname langci@nemotron.sft.change.arc-e.hi\endcsname{\ensuremath{+0.0}}
\expandafter\def\csname langci@nemotron.sft.change.arc-e.lo\endcsname{\ensuremath{-1.5}}
\expandafter\def\csname langci@nemotron.sft.change.arc-e.q\endcsname{0.279}
\expandafter\def\csname langci@nemotron.sft.change.avg\endcsname{\ensuremath{+0.31}}
\expandafter\def\csname langci@nemotron.sft.change.avg.hi\endcsname{\ensuremath{+0.82}}
\expandafter\def\csname langci@nemotron.sft.change.avg.lo\endcsname{\ensuremath{-0.17}}
\expandafter\def\csname langci@nemotron.sft.change.avg.q\endcsname{0.479}
\expandafter\def\csname langci@nemotron.sft.change.boolq\endcsname{\ensuremath{+1.0}}
\expandafter\def\csname langci@nemotron.sft.change.boolq.hi\endcsname{\ensuremath{+2.0}}
\expandafter\def\csname langci@nemotron.sft.change.boolq.lo\endcsname{\ensuremath{-0.1}}
\expandafter\def\csname langci@nemotron.sft.change.boolq.q\endcsname{0.347}
\expandafter\def\csname langci@nemotron.sft.change.copa\endcsname{\ensuremath{+0.0}}
\expandafter\def\csname langci@nemotron.sft.change.copa.hi\endcsname{\ensuremath{+4.0}}
\expandafter\def\csname langci@nemotron.sft.change.copa.lo\endcsname{\ensuremath{-4.0}}
\expandafter\def\csname langci@nemotron.sft.change.copa.q\endcsname{1.000}
\expandafter\def\csname langci@nemotron.sft.change.csqa\endcsname{\ensuremath{+1.6}}
\expandafter\def\csname langci@nemotron.sft.change.csqa.hi\endcsname{\ensuremath{+3.7}}
\expandafter\def\csname langci@nemotron.sft.change.csqa.lo\endcsname{\ensuremath{-0.7}}
\expandafter\def\csname langci@nemotron.sft.change.csqa.q\endcsname{0.484}
\expandafter\def\csname langci@nemotron.sft.change.hellas\endcsname{\ensuremath{+1.9}}
\expandafter\def\csname langci@nemotron.sft.change.hellas.hi\endcsname{\ensuremath{+2.3}}
\expandafter\def\csname langci@nemotron.sft.change.hellas.lo\endcsname{\ensuremath{+1.5}}
\expandafter\def\csname langci@nemotron.sft.change.hellas.q\endcsname{0.003}
\expandafter\def\csname langci@nemotron.sft.change.lambada\endcsname{\ensuremath{+0.1}}
\expandafter\def\csname langci@nemotron.sft.change.lambada.hi\endcsname{\ensuremath{+0.8}}
\expandafter\def\csname langci@nemotron.sft.change.lambada.lo\endcsname{\ensuremath{-0.6}}
\expandafter\def\csname langci@nemotron.sft.change.lambada.q\endcsname{1.000}
\expandafter\def\csname langci@nemotron.sft.change.mmlu\endcsname{\ensuremath{+0.2}}
\expandafter\def\csname langci@nemotron.sft.change.mmlu.hi\endcsname{\ensuremath{+0.9}}
\expandafter\def\csname langci@nemotron.sft.change.mmlu.lo\endcsname{\ensuremath{-0.4}}
\expandafter\def\csname langci@nemotron.sft.change.mmlu.q\endcsname{0.922}
\expandafter\def\csname langci@nemotron.sft.change.obqa\endcsname{\ensuremath{-0.4}}
\expandafter\def\csname langci@nemotron.sft.change.obqa.hi\endcsname{\ensuremath{+0.8}}
\expandafter\def\csname langci@nemotron.sft.change.obqa.lo\endcsname{\ensuremath{-1.6}}
\expandafter\def\csname langci@nemotron.sft.change.obqa.q\endcsname{0.967}
\expandafter\def\csname langci@nemotron.sft.change.piqa\endcsname{\ensuremath{+0.3}}
\expandafter\def\csname langci@nemotron.sft.change.piqa.hi\endcsname{\ensuremath{+1.1}}
\expandafter\def\csname langci@nemotron.sft.change.piqa.lo\endcsname{\ensuremath{-0.5}}
\expandafter\def\csname langci@nemotron.sft.change.piqa.q\endcsname{0.766}
\expandafter\def\csname langci@nemotron.sft.change.winog\endcsname{\ensuremath{-0.4}}
\expandafter\def\csname langci@nemotron.sft.change.winog.hi\endcsname{\ensuremath{+1.0}}
\expandafter\def\csname langci@nemotron.sft.change.winog.lo\endcsname{\ensuremath{-1.7}}
\expandafter\def\csname langci@nemotron.sft.change.winog.q\endcsname{0.967}
\expandafter\def\csname langci@nemotron.sft.copa\endcsname{83.0}
\expandafter\def\csname langci@nemotron.sft.csqa\endcsname{52.2}
\expandafter\def\csname langci@nemotron.sft.hellas\endcsname{71.9}
\expandafter\def\csname langci@nemotron.sft.lambada\endcsname{60.2}
\expandafter\def\csname langci@nemotron.sft.mmlu\endcsname{46.8}
\expandafter\def\csname langci@nemotron.sft.obqa\endcsname{41.4}
\expandafter\def\csname langci@nemotron.sft.piqa\endcsname{78.5}
\expandafter\def\csname langci@nemotron.sft.winog\endcsname{64.2}
\expandafter\def\csname langci@fl.mv.4k.arc-c\endcsname{\ensuremath{+2.0}}
\expandafter\def\csname langci@fl.mv.4k.arc-c.lo\endcsname{\ensuremath{-0.3}}
\expandafter\def\csname langci@fl.mv.4k.arc-c.hi\endcsname{\ensuremath{+4.4}}
\expandafter\def\csname langci@fl.mv.4k.arc-c.q\endcsname{\ensuremath{q = 0.162}}
\expandafter\def\csname langci@fl.mv.4k.arc-e\endcsname{\ensuremath{+2.1}}
\expandafter\def\csname langci@fl.mv.4k.arc-e.lo\endcsname{\ensuremath{+0.6}}
\expandafter\def\csname langci@fl.mv.4k.arc-e.hi\endcsname{\ensuremath{+3.6}}
\expandafter\def\csname langci@fl.mv.4k.arc-e.q\endcsname{\ensuremath{q = 0.018}}
\expandafter\def\csname langci@fl.mv.4k.boolq\endcsname{\ensuremath{+8.7}}
\expandafter\def\csname langci@fl.mv.4k.boolq.lo\endcsname{\ensuremath{+7.0}}
\expandafter\def\csname langci@fl.mv.4k.boolq.hi\endcsname{\ensuremath{+10.4}}
\expandafter\def\csname langci@fl.mv.4k.boolq.q\endcsname{\ensuremath{q = 0.001}}
\expandafter\def\csname langci@fl.mv.4k.csqa\endcsname{\ensuremath{+28.9}}
\expandafter\def\csname langci@fl.mv.4k.csqa.lo\endcsname{\ensuremath{+25.0}}
\expandafter\def\csname langci@fl.mv.4k.csqa.hi\endcsname{\ensuremath{+32.4}}
\expandafter\def\csname langci@fl.mv.4k.csqa.q\endcsname{\ensuremath{q = 0.001}}
\expandafter\def\csname langci@fl.mv.4k.copa\endcsname{\ensuremath{-2.0}}
\expandafter\def\csname langci@fl.mv.4k.copa.lo\endcsname{\ensuremath{-8.0}}
\expandafter\def\csname langci@fl.mv.4k.copa.hi\endcsname{\ensuremath{+4.0}}
\expandafter\def\csname langci@fl.mv.4k.copa.q\endcsname{\ensuremath{q = 0.749}}
\expandafter\def\csname langci@fl.mv.4k.hellas\endcsname{\ensuremath{+2.3}}
\expandafter\def\csname langci@fl.mv.4k.hellas.lo\endcsname{\ensuremath{+1.7}}
\expandafter\def\csname langci@fl.mv.4k.hellas.hi\endcsname{\ensuremath{+3.0}}
\expandafter\def\csname langci@fl.mv.4k.hellas.q\endcsname{\ensuremath{q = 0.001}}
\expandafter\def\csname langci@fl.mv.4k.lambada\endcsname{\ensuremath{-3.0}}
\expandafter\def\csname langci@fl.mv.4k.lambada.lo\endcsname{\ensuremath{-4.2}}
\expandafter\def\csname langci@fl.mv.4k.lambada.hi\endcsname{\ensuremath{-1.8}}
\expandafter\def\csname langci@fl.mv.4k.lambada.q\endcsname{\ensuremath{q = 0.001}}
\expandafter\def\csname langci@fl.mv.4k.mmlu\endcsname{\ensuremath{+16.1}}
\expandafter\def\csname langci@fl.mv.4k.mmlu.lo\endcsname{\ensuremath{+15.1}}
\expandafter\def\csname langci@fl.mv.4k.mmlu.hi\endcsname{\ensuremath{+17.2}}
\expandafter\def\csname langci@fl.mv.4k.mmlu.q\endcsname{\ensuremath{q = 0.001}}
\expandafter\def\csname langci@fl.mv.4k.obqa\endcsname{\ensuremath{-2.2}}
\expandafter\def\csname langci@fl.mv.4k.obqa.lo\endcsname{\ensuremath{-5.4}}
\expandafter\def\csname langci@fl.mv.4k.obqa.hi\endcsname{\ensuremath{+1.0}}
\expandafter\def\csname langci@fl.mv.4k.obqa.q\endcsname{\ensuremath{q = 0.265}}
\expandafter\def\csname langci@fl.mv.4k.piqa\endcsname{\ensuremath{-0.1}}
\expandafter\def\csname langci@fl.mv.4k.piqa.lo\endcsname{\ensuremath{-1.5}}
\expandafter\def\csname langci@fl.mv.4k.piqa.hi\endcsname{\ensuremath{+1.4}}
\expandafter\def\csname langci@fl.mv.4k.piqa.q\endcsname{\ensuremath{q = 0.995}}
\expandafter\def\csname langci@fl.mv.4k.winog\endcsname{\ensuremath{-0.5}}
\expandafter\def\csname langci@fl.mv.4k.winog.lo\endcsname{\ensuremath{-3.4}}
\expandafter\def\csname langci@fl.mv.4k.winog.hi\endcsname{\ensuremath{+2.5}}
\expandafter\def\csname langci@fl.mv.4k.winog.q\endcsname{\ensuremath{q = 0.908}}
\expandafter\def\csname langci@fl.mv.4k.avg\endcsname{\ensuremath{+4.78}}
\expandafter\def\csname langci@fl.mv.4k.avg.lo\endcsname{\ensuremath{+3.94}}
\expandafter\def\csname langci@fl.mv.4k.avg.hi\endcsname{\ensuremath{+5.60}}
\expandafter\def\csname langci@fl.mv.4k.avg.q\endcsname{\ensuremath{q < 0.001}}
\expandafter\def\csname langci@fl.comma.4k.arc-c\endcsname{\ensuremath{+3.7}}
\expandafter\def\csname langci@fl.comma.4k.arc-c.lo\endcsname{\ensuremath{+1.3}}
\expandafter\def\csname langci@fl.comma.4k.arc-c.hi\endcsname{\ensuremath{+6.1}}
\expandafter\def\csname langci@fl.comma.4k.arc-c.q\endcsname{\ensuremath{q = 0.016}}
\expandafter\def\csname langci@fl.comma.4k.arc-e\endcsname{\ensuremath{+6.3}}
\expandafter\def\csname langci@fl.comma.4k.arc-e.lo\endcsname{\ensuremath{+4.6}}
\expandafter\def\csname langci@fl.comma.4k.arc-e.hi\endcsname{\ensuremath{+8.0}}
\expandafter\def\csname langci@fl.comma.4k.arc-e.q\endcsname{\ensuremath{q = 0.001}}
\expandafter\def\csname langci@fl.comma.4k.boolq\endcsname{\ensuremath{+12.0}}
\expandafter\def\csname langci@fl.comma.4k.boolq.lo\endcsname{\ensuremath{+10.2}}
\expandafter\def\csname langci@fl.comma.4k.boolq.hi\endcsname{\ensuremath{+13.9}}
\expandafter\def\csname langci@fl.comma.4k.boolq.q\endcsname{\ensuremath{q = 0.001}}
\expandafter\def\csname langci@fl.comma.4k.csqa\endcsname{\ensuremath{+31.7}}
\expandafter\def\csname langci@fl.comma.4k.csqa.lo\endcsname{\ensuremath{+28.1}}
\expandafter\def\csname langci@fl.comma.4k.csqa.hi\endcsname{\ensuremath{+35.2}}
\expandafter\def\csname langci@fl.comma.4k.csqa.q\endcsname{\ensuremath{q = 0.001}}
\expandafter\def\csname langci@fl.comma.4k.copa\endcsname{\ensuremath{+0.0}}
\expandafter\def\csname langci@fl.comma.4k.copa.lo\endcsname{\ensuremath{-6.0}}
\expandafter\def\csname langci@fl.comma.4k.copa.hi\endcsname{\ensuremath{+6.0}}
\expandafter\def\csname langci@fl.comma.4k.copa.q\endcsname{\ensuremath{q = 1.000}}
\expandafter\def\csname langci@fl.comma.4k.hellas\endcsname{\ensuremath{+1.9}}
\expandafter\def\csname langci@fl.comma.4k.hellas.lo\endcsname{\ensuremath{+1.3}}
\expandafter\def\csname langci@fl.comma.4k.hellas.hi\endcsname{\ensuremath{+2.5}}
\expandafter\def\csname langci@fl.comma.4k.hellas.q\endcsname{\ensuremath{q = 0.001}}
\expandafter\def\csname langci@fl.comma.4k.lambada\endcsname{\ensuremath{-1.1}}
\expandafter\def\csname langci@fl.comma.4k.lambada.lo\endcsname{\ensuremath{-2.2}}
\expandafter\def\csname langci@fl.comma.4k.lambada.hi\endcsname{\ensuremath{+0.1}}
\expandafter\def\csname langci@fl.comma.4k.lambada.q\endcsname{\ensuremath{q = 0.123}}
\expandafter\def\csname langci@fl.comma.4k.mmlu\endcsname{\ensuremath{+13.8}}
\expandafter\def\csname langci@fl.comma.4k.mmlu.lo\endcsname{\ensuremath{+12.7}}
\expandafter\def\csname langci@fl.comma.4k.mmlu.hi\endcsname{\ensuremath{+14.9}}
\expandafter\def\csname langci@fl.comma.4k.mmlu.q\endcsname{\ensuremath{q = 0.001}}
\expandafter\def\csname langci@fl.comma.4k.obqa\endcsname{\ensuremath{+3.6}}
\expandafter\def\csname langci@fl.comma.4k.obqa.lo\endcsname{\ensuremath{+0.8}}
\expandafter\def\csname langci@fl.comma.4k.obqa.hi\endcsname{\ensuremath{+6.6}}
\expandafter\def\csname langci@fl.comma.4k.obqa.q\endcsname{\ensuremath{q = 0.012}}
\expandafter\def\csname langci@fl.comma.4k.piqa\endcsname{\ensuremath{+0.1}}
\expandafter\def\csname langci@fl.comma.4k.piqa.lo\endcsname{\ensuremath{-1.4}}
\expandafter\def\csname langci@fl.comma.4k.piqa.hi\endcsname{\ensuremath{+1.5}}
\expandafter\def\csname langci@fl.comma.4k.piqa.q\endcsname{\ensuremath{q = 0.995}}
\expandafter\def\csname langci@fl.comma.4k.winog\endcsname{\ensuremath{+0.2}}
\expandafter\def\csname langci@fl.comma.4k.winog.lo\endcsname{\ensuremath{-2.9}}
\expandafter\def\csname langci@fl.comma.4k.winog.hi\endcsname{\ensuremath{+3.2}}
\expandafter\def\csname langci@fl.comma.4k.winog.q\endcsname{\ensuremath{q = 0.991}}
\expandafter\def\csname langci@fl.comma.4k.avg\endcsname{\ensuremath{+6.57}}
\expandafter\def\csname langci@fl.comma.4k.avg.lo\endcsname{\ensuremath{+5.76}}
\expandafter\def\csname langci@fl.comma.4k.avg.hi\endcsname{\ensuremath{+7.39}}
\expandafter\def\csname langci@fl.comma.4k.avg.q\endcsname{\ensuremath{q < 0.001}}
\expandafter\def\csname langci@fl.nemotron.4k.arc-c\endcsname{\ensuremath{-0.1}}
\expandafter\def\csname langci@fl.nemotron.4k.arc-c.lo\endcsname{\ensuremath{-2.2}}
\expandafter\def\csname langci@fl.nemotron.4k.arc-c.hi\endcsname{\ensuremath{+2.0}}
\expandafter\def\csname langci@fl.nemotron.4k.arc-c.q\endcsname{\ensuremath{q = 0.995}}
\expandafter\def\csname langci@fl.nemotron.4k.arc-e\endcsname{\ensuremath{-0.6}}
\expandafter\def\csname langci@fl.nemotron.4k.arc-e.lo\endcsname{\ensuremath{-1.9}}
\expandafter\def\csname langci@fl.nemotron.4k.arc-e.hi\endcsname{\ensuremath{+0.7}}
\expandafter\def\csname langci@fl.nemotron.4k.arc-e.q\endcsname{\ensuremath{q = 0.507}}
\expandafter\def\csname langci@fl.nemotron.4k.boolq\endcsname{\ensuremath{+1.9}}
\expandafter\def\csname langci@fl.nemotron.4k.boolq.lo\endcsname{\ensuremath{+0.4}}
\expandafter\def\csname langci@fl.nemotron.4k.boolq.hi\endcsname{\ensuremath{+3.4}}
\expandafter\def\csname langci@fl.nemotron.4k.boolq.q\endcsname{\ensuremath{q = 0.024}}
\expandafter\def\csname langci@fl.nemotron.4k.csqa\endcsname{\ensuremath{+13.4}}
\expandafter\def\csname langci@fl.nemotron.4k.csqa.lo\endcsname{\ensuremath{+10.4}}
\expandafter\def\csname langci@fl.nemotron.4k.csqa.hi\endcsname{\ensuremath{+16.5}}
\expandafter\def\csname langci@fl.nemotron.4k.csqa.q\endcsname{\ensuremath{q = 0.001}}
\expandafter\def\csname langci@fl.nemotron.4k.copa\endcsname{\ensuremath{-5.0}}
\expandafter\def\csname langci@fl.nemotron.4k.copa.lo\endcsname{\ensuremath{-12.0}}
\expandafter\def\csname langci@fl.nemotron.4k.copa.hi\endcsname{\ensuremath{+2.0}}
\expandafter\def\csname langci@fl.nemotron.4k.copa.q\endcsname{\ensuremath{q = 0.308}}
\expandafter\def\csname langci@fl.nemotron.4k.hellas\endcsname{\ensuremath{-2.6}}
\expandafter\def\csname langci@fl.nemotron.4k.hellas.lo\endcsname{\ensuremath{-3.1}}
\expandafter\def\csname langci@fl.nemotron.4k.hellas.hi\endcsname{\ensuremath{-2.1}}
\expandafter\def\csname langci@fl.nemotron.4k.hellas.q\endcsname{\ensuremath{q = 0.001}}
\expandafter\def\csname langci@fl.nemotron.4k.lambada\endcsname{\ensuremath{-0.4}}
\expandafter\def\csname langci@fl.nemotron.4k.lambada.lo\endcsname{\ensuremath{-1.5}}
\expandafter\def\csname langci@fl.nemotron.4k.lambada.hi\endcsname{\ensuremath{+0.8}}
\expandafter\def\csname langci@fl.nemotron.4k.lambada.q\endcsname{\ensuremath{q = 0.710}}
\expandafter\def\csname langci@fl.nemotron.4k.mmlu\endcsname{\ensuremath{+4.1}}
\expandafter\def\csname langci@fl.nemotron.4k.mmlu.lo\endcsname{\ensuremath{+3.2}}
\expandafter\def\csname langci@fl.nemotron.4k.mmlu.hi\endcsname{\ensuremath{+5.0}}
\expandafter\def\csname langci@fl.nemotron.4k.mmlu.q\endcsname{\ensuremath{q = 0.001}}
\expandafter\def\csname langci@fl.nemotron.4k.obqa\endcsname{\ensuremath{-3.4}}
\expandafter\def\csname langci@fl.nemotron.4k.obqa.lo\endcsname{\ensuremath{-6.4}}
\expandafter\def\csname langci@fl.nemotron.4k.obqa.hi\endcsname{\ensuremath{-0.6}}
\expandafter\def\csname langci@fl.nemotron.4k.obqa.q\endcsname{\ensuremath{q = 0.044}}
\expandafter\def\csname langci@fl.nemotron.4k.piqa\endcsname{\ensuremath{-1.1}}
\expandafter\def\csname langci@fl.nemotron.4k.piqa.lo\endcsname{\ensuremath{-2.3}}
\expandafter\def\csname langci@fl.nemotron.4k.piqa.hi\endcsname{\ensuremath{+0.2}}
\expandafter\def\csname langci@fl.nemotron.4k.piqa.q\endcsname{\ensuremath{q = 0.169}}
\expandafter\def\csname langci@fl.nemotron.4k.winog\endcsname{\ensuremath{-2.1}}
\expandafter\def\csname langci@fl.nemotron.4k.winog.lo\endcsname{\ensuremath{-4.7}}
\expandafter\def\csname langci@fl.nemotron.4k.winog.hi\endcsname{\ensuremath{+0.5}}
\expandafter\def\csname langci@fl.nemotron.4k.winog.q\endcsname{\ensuremath{q = 0.202}}
\expandafter\def\csname langci@fl.nemotron.4k.avg\endcsname{\ensuremath{+0.38}}
\expandafter\def\csname langci@fl.nemotron.4k.avg.lo\endcsname{\ensuremath{-0.42}}
\expandafter\def\csname langci@fl.nemotron.4k.avg.hi\endcsname{\ensuremath{+1.21}}
\expandafter\def\csname langci@fl.nemotron.4k.avg.q\endcsname{\ensuremath{q = 0.377}}
\expandafter\def\csname langci@fl.fineweb.4k.arc-c\endcsname{\ensuremath{+1.0}}
\expandafter\def\csname langci@fl.fineweb.4k.arc-c.lo\endcsname{\ensuremath{-1.5}}
\expandafter\def\csname langci@fl.fineweb.4k.arc-c.hi\endcsname{\ensuremath{+3.3}}
\expandafter\def\csname langci@fl.fineweb.4k.arc-c.q\endcsname{\ensuremath{q = 0.597}}
\expandafter\def\csname langci@fl.fineweb.4k.arc-e\endcsname{\ensuremath{+3.0}}
\expandafter\def\csname langci@fl.fineweb.4k.arc-e.lo\endcsname{\ensuremath{+1.7}}
\expandafter\def\csname langci@fl.fineweb.4k.arc-e.hi\endcsname{\ensuremath{+4.3}}
\expandafter\def\csname langci@fl.fineweb.4k.arc-e.q\endcsname{\ensuremath{q = 0.001}}
\expandafter\def\csname langci@fl.fineweb.4k.boolq\endcsname{\ensuremath{+12.4}}
\expandafter\def\csname langci@fl.fineweb.4k.boolq.lo\endcsname{\ensuremath{+10.6}}
\expandafter\def\csname langci@fl.fineweb.4k.boolq.hi\endcsname{\ensuremath{+14.3}}
\expandafter\def\csname langci@fl.fineweb.4k.boolq.q\endcsname{\ensuremath{q = 0.001}}
\expandafter\def\csname langci@fl.fineweb.4k.csqa\endcsname{\ensuremath{+34.6}}
\expandafter\def\csname langci@fl.fineweb.4k.csqa.lo\endcsname{\ensuremath{+31.2}}
\expandafter\def\csname langci@fl.fineweb.4k.csqa.hi\endcsname{\ensuremath{+38.2}}
\expandafter\def\csname langci@fl.fineweb.4k.csqa.q\endcsname{\ensuremath{q = 0.001}}
\expandafter\def\csname langci@fl.fineweb.4k.copa\endcsname{\ensuremath{-3.0}}
\expandafter\def\csname langci@fl.fineweb.4k.copa.lo\endcsname{\ensuremath{-9.0}}
\expandafter\def\csname langci@fl.fineweb.4k.copa.hi\endcsname{\ensuremath{+2.0}}
\expandafter\def\csname langci@fl.fineweb.4k.copa.q\endcsname{\ensuremath{q = 0.441}}
\expandafter\def\csname langci@fl.fineweb.4k.hellas\endcsname{\ensuremath{-1.7}}
\expandafter\def\csname langci@fl.fineweb.4k.hellas.lo\endcsname{\ensuremath{-2.3}}
\expandafter\def\csname langci@fl.fineweb.4k.hellas.hi\endcsname{\ensuremath{-1.2}}
\expandafter\def\csname langci@fl.fineweb.4k.hellas.q\endcsname{\ensuremath{q = 0.001}}
\expandafter\def\csname langci@fl.fineweb.4k.lambada\endcsname{\ensuremath{-1.0}}
\expandafter\def\csname langci@fl.fineweb.4k.lambada.lo\endcsname{\ensuremath{-2.3}}
\expandafter\def\csname langci@fl.fineweb.4k.lambada.hi\endcsname{\ensuremath{+0.1}}
\expandafter\def\csname langci@fl.fineweb.4k.lambada.q\endcsname{\ensuremath{q = 0.144}}
\expandafter\def\csname langci@fl.fineweb.4k.mmlu\endcsname{\ensuremath{+21.4}}
\expandafter\def\csname langci@fl.fineweb.4k.mmlu.lo\endcsname{\ensuremath{+20.3}}
\expandafter\def\csname langci@fl.fineweb.4k.mmlu.hi\endcsname{\ensuremath{+22.5}}
\expandafter\def\csname langci@fl.fineweb.4k.mmlu.q\endcsname{\ensuremath{q = 0.001}}
\expandafter\def\csname langci@fl.fineweb.4k.obqa\endcsname{\ensuremath{+0.6}}
\expandafter\def\csname langci@fl.fineweb.4k.obqa.lo\endcsname{\ensuremath{-2.6}}
\expandafter\def\csname langci@fl.fineweb.4k.obqa.hi\endcsname{\ensuremath{+4.0}}
\expandafter\def\csname langci@fl.fineweb.4k.obqa.q\endcsname{\ensuremath{q = 0.918}}
\expandafter\def\csname langci@fl.fineweb.4k.piqa\endcsname{\ensuremath{-0.3}}
\expandafter\def\csname langci@fl.fineweb.4k.piqa.lo\endcsname{\ensuremath{-1.6}}
\expandafter\def\csname langci@fl.fineweb.4k.piqa.hi\endcsname{\ensuremath{+1.0}}
\expandafter\def\csname langci@fl.fineweb.4k.piqa.q\endcsname{\ensuremath{q = 0.802}}
\expandafter\def\csname langci@fl.fineweb.4k.winog\endcsname{\ensuremath{+0.2}}
\expandafter\def\csname langci@fl.fineweb.4k.winog.lo\endcsname{\ensuremath{-2.6}}
\expandafter\def\csname langci@fl.fineweb.4k.winog.hi\endcsname{\ensuremath{+2.9}}
\expandafter\def\csname langci@fl.fineweb.4k.winog.q\endcsname{\ensuremath{q = 0.995}}
\expandafter\def\csname langci@fl.fineweb.4k.avg\endcsname{\ensuremath{+6.10}}
\expandafter\def\csname langci@fl.fineweb.4k.avg.lo\endcsname{\ensuremath{+5.31}}
\expandafter\def\csname langci@fl.fineweb.4k.avg.hi\endcsname{\ensuremath{+6.84}}
\expandafter\def\csname langci@fl.fineweb.4k.avg.q\endcsname{\ensuremath{q < 0.001}}
\expandafter\def\csname langci@fl.mv-nemotron.4k.arc-c\endcsname{\ensuremath{-12.0}}
\expandafter\def\csname langci@fl.mv-nemotron.4k.arc-c.lo\endcsname{\ensuremath{-14.4}}
\expandafter\def\csname langci@fl.mv-nemotron.4k.arc-c.hi\endcsname{\ensuremath{-9.6}}
\expandafter\def\csname langci@fl.mv-nemotron.4k.arc-c.q\endcsname{\ensuremath{q < 0.001}}
\expandafter\def\csname langci@fl.mv-nemotron.4k.arc-e\endcsname{\ensuremath{-9.4}}
\expandafter\def\csname langci@fl.mv-nemotron.4k.arc-e.lo\endcsname{\ensuremath{-11.0}}
\expandafter\def\csname langci@fl.mv-nemotron.4k.arc-e.hi\endcsname{\ensuremath{-7.8}}
\expandafter\def\csname langci@fl.mv-nemotron.4k.arc-e.q\endcsname{\ensuremath{q < 0.001}}
\expandafter\def\csname langci@fl.mv-nemotron.4k.boolq\endcsname{\ensuremath{-5.8}}
\expandafter\def\csname langci@fl.mv-nemotron.4k.boolq.lo\endcsname{\ensuremath{-7.3}}
\expandafter\def\csname langci@fl.mv-nemotron.4k.boolq.hi\endcsname{\ensuremath{-4.3}}
\expandafter\def\csname langci@fl.mv-nemotron.4k.boolq.q\endcsname{\ensuremath{q < 0.001}}
\expandafter\def\csname langci@fl.mv-nemotron.4k.csqa\endcsname{\ensuremath{-10.7}}
\expandafter\def\csname langci@fl.mv-nemotron.4k.csqa.lo\endcsname{\ensuremath{-13.8}}
\expandafter\def\csname langci@fl.mv-nemotron.4k.csqa.hi\endcsname{\ensuremath{-7.8}}
\expandafter\def\csname langci@fl.mv-nemotron.4k.csqa.q\endcsname{\ensuremath{q < 0.001}}
\expandafter\def\csname langci@fl.mv-nemotron.4k.copa\endcsname{\ensuremath{-9.0}}
\expandafter\def\csname langci@fl.mv-nemotron.4k.copa.lo\endcsname{\ensuremath{-16.0}}
\expandafter\def\csname langci@fl.mv-nemotron.4k.copa.hi\endcsname{\ensuremath{-2.0}}
\expandafter\def\csname langci@fl.mv-nemotron.4k.copa.q\endcsname{\ensuremath{q = 0.013}}
\expandafter\def\csname langci@fl.mv-nemotron.4k.hellas\endcsname{\ensuremath{-14.4}}
\expandafter\def\csname langci@fl.mv-nemotron.4k.hellas.lo\endcsname{\ensuremath{-15.1}}
\expandafter\def\csname langci@fl.mv-nemotron.4k.hellas.hi\endcsname{\ensuremath{-13.6}}
\expandafter\def\csname langci@fl.mv-nemotron.4k.hellas.q\endcsname{\ensuremath{q < 0.001}}
\expandafter\def\csname langci@fl.mv-nemotron.4k.lambada\endcsname{\ensuremath{-9.5}}
\expandafter\def\csname langci@fl.mv-nemotron.4k.lambada.lo\endcsname{\ensuremath{-10.8}}
\expandafter\def\csname langci@fl.mv-nemotron.4k.lambada.hi\endcsname{\ensuremath{-8.3}}
\expandafter\def\csname langci@fl.mv-nemotron.4k.lambada.q\endcsname{\ensuremath{q < 0.001}}
\expandafter\def\csname langci@fl.mv-nemotron.4k.mmlu\endcsname{\ensuremath{-8.5}}
\expandafter\def\csname langci@fl.mv-nemotron.4k.mmlu.lo\endcsname{\ensuremath{-9.4}}
\expandafter\def\csname langci@fl.mv-nemotron.4k.mmlu.hi\endcsname{\ensuremath{-7.6}}
\expandafter\def\csname langci@fl.mv-nemotron.4k.mmlu.q\endcsname{\ensuremath{q < 0.001}}
\expandafter\def\csname langci@fl.mv-nemotron.4k.obqa\endcsname{\ensuremath{-4.4}}
\expandafter\def\csname langci@fl.mv-nemotron.4k.obqa.lo\endcsname{\ensuremath{-7.6}}
\expandafter\def\csname langci@fl.mv-nemotron.4k.obqa.hi\endcsname{\ensuremath{-1.2}}
\expandafter\def\csname langci@fl.mv-nemotron.4k.obqa.q\endcsname{\ensuremath{q = 0.012}}
\expandafter\def\csname langci@fl.mv-nemotron.4k.piqa\endcsname{\ensuremath{-7.2}}
\expandafter\def\csname langci@fl.mv-nemotron.4k.piqa.lo\endcsname{\ensuremath{-8.9}}
\expandafter\def\csname langci@fl.mv-nemotron.4k.piqa.hi\endcsname{\ensuremath{-5.5}}
\expandafter\def\csname langci@fl.mv-nemotron.4k.piqa.q\endcsname{\ensuremath{q < 0.001}}
\expandafter\def\csname langci@fl.mv-nemotron.4k.winog\endcsname{\ensuremath{-5.1}}
\expandafter\def\csname langci@fl.mv-nemotron.4k.winog.lo\endcsname{\ensuremath{-8.3}}
\expandafter\def\csname langci@fl.mv-nemotron.4k.winog.hi\endcsname{\ensuremath{-2.1}}
\expandafter\def\csname langci@fl.mv-nemotron.4k.winog.q\endcsname{\ensuremath{q < 0.001}}
\expandafter\def\csname langci@fl.mv-nemotron.4k.avg\endcsname{\ensuremath{-8.73}}
\expandafter\def\csname langci@fl.mv-nemotron.4k.avg.lo\endcsname{\ensuremath{-9.65}}
\expandafter\def\csname langci@fl.mv-nemotron.4k.avg.hi\endcsname{\ensuremath{-7.83}}
\expandafter\def\csname langci@fl.mv-nemotron.4k.avg.q\endcsname{\ensuremath{q < 0.001}}
\expandafter\def\csname langci@fl.mv-fineweb.4k.arc-c\endcsname{\ensuremath{-9.2}}
\expandafter\def\csname langci@fl.mv-fineweb.4k.arc-c.lo\endcsname{\ensuremath{-11.7}}
\expandafter\def\csname langci@fl.mv-fineweb.4k.arc-c.hi\endcsname{\ensuremath{-6.7}}
\expandafter\def\csname langci@fl.mv-fineweb.4k.arc-c.q\endcsname{\ensuremath{q < 0.001}}
\expandafter\def\csname langci@fl.mv-fineweb.4k.arc-e\endcsname{\ensuremath{-9.0}}
\expandafter\def\csname langci@fl.mv-fineweb.4k.arc-e.lo\endcsname{\ensuremath{-10.6}}
\expandafter\def\csname langci@fl.mv-fineweb.4k.arc-e.hi\endcsname{\ensuremath{-7.4}}
\expandafter\def\csname langci@fl.mv-fineweb.4k.arc-e.q\endcsname{\ensuremath{q < 0.001}}
\expandafter\def\csname langci@fl.mv-fineweb.4k.boolq\endcsname{\ensuremath{-3.8}}
\expandafter\def\csname langci@fl.mv-fineweb.4k.boolq.lo\endcsname{\ensuremath{-5.1}}
\expandafter\def\csname langci@fl.mv-fineweb.4k.boolq.hi\endcsname{\ensuremath{-2.4}}
\expandafter\def\csname langci@fl.mv-fineweb.4k.boolq.q\endcsname{\ensuremath{q < 0.001}}
\expandafter\def\csname langci@fl.mv-fineweb.4k.csqa\endcsname{\ensuremath{-4.3}}
\expandafter\def\csname langci@fl.mv-fineweb.4k.csqa.lo\endcsname{\ensuremath{-7.3}}
\expandafter\def\csname langci@fl.mv-fineweb.4k.csqa.hi\endcsname{\ensuremath{-1.6}}
\expandafter\def\csname langci@fl.mv-fineweb.4k.csqa.q\endcsname{\ensuremath{q < 0.001}}
\expandafter\def\csname langci@fl.mv-fineweb.4k.copa\endcsname{\ensuremath{-8.0}}
\expandafter\def\csname langci@fl.mv-fineweb.4k.copa.lo\endcsname{\ensuremath{-16.0}}
\expandafter\def\csname langci@fl.mv-fineweb.4k.copa.hi\endcsname{\ensuremath{+0.0}}
\expandafter\def\csname langci@fl.mv-fineweb.4k.copa.q\endcsname{\ensuremath{q = 0.069}}
\expandafter\def\csname langci@fl.mv-fineweb.4k.hellas\endcsname{\ensuremath{-10.8}}
\expandafter\def\csname langci@fl.mv-fineweb.4k.hellas.lo\endcsname{\ensuremath{-11.6}}
\expandafter\def\csname langci@fl.mv-fineweb.4k.hellas.hi\endcsname{\ensuremath{-10.1}}
\expandafter\def\csname langci@fl.mv-fineweb.4k.hellas.q\endcsname{\ensuremath{q < 0.001}}
\expandafter\def\csname langci@fl.mv-fineweb.4k.lambada\endcsname{\ensuremath{-6.5}}
\expandafter\def\csname langci@fl.mv-fineweb.4k.lambada.lo\endcsname{\ensuremath{-7.8}}
\expandafter\def\csname langci@fl.mv-fineweb.4k.lambada.hi\endcsname{\ensuremath{-5.3}}
\expandafter\def\csname langci@fl.mv-fineweb.4k.lambada.q\endcsname{\ensuremath{q < 0.001}}
\expandafter\def\csname langci@fl.mv-fineweb.4k.mmlu\endcsname{\ensuremath{-5.5}}
\expandafter\def\csname langci@fl.mv-fineweb.4k.mmlu.lo\endcsname{\ensuremath{-6.4}}
\expandafter\def\csname langci@fl.mv-fineweb.4k.mmlu.hi\endcsname{\ensuremath{-4.6}}
\expandafter\def\csname langci@fl.mv-fineweb.4k.mmlu.q\endcsname{\ensuremath{q < 0.001}}
\expandafter\def\csname langci@fl.mv-fineweb.4k.obqa\endcsname{\ensuremath{-8.8}}
\expandafter\def\csname langci@fl.mv-fineweb.4k.obqa.lo\endcsname{\ensuremath{-12.2}}
\expandafter\def\csname langci@fl.mv-fineweb.4k.obqa.hi\endcsname{\ensuremath{-5.2}}
\expandafter\def\csname langci@fl.mv-fineweb.4k.obqa.q\endcsname{\ensuremath{q < 0.001}}
\expandafter\def\csname langci@fl.mv-fineweb.4k.piqa\endcsname{\ensuremath{-6.5}}
\expandafter\def\csname langci@fl.mv-fineweb.4k.piqa.lo\endcsname{\ensuremath{-8.1}}
\expandafter\def\csname langci@fl.mv-fineweb.4k.piqa.hi\endcsname{\ensuremath{-4.9}}
\expandafter\def\csname langci@fl.mv-fineweb.4k.piqa.q\endcsname{\ensuremath{q < 0.001}}
\expandafter\def\csname langci@fl.mv-fineweb.4k.winog\endcsname{\ensuremath{-4.8}}
\expandafter\def\csname langci@fl.mv-fineweb.4k.winog.lo\endcsname{\ensuremath{-7.8}}
\expandafter\def\csname langci@fl.mv-fineweb.4k.winog.hi\endcsname{\ensuremath{-1.9}}
\expandafter\def\csname langci@fl.mv-fineweb.4k.winog.q\endcsname{\ensuremath{q = 0.003}}
\expandafter\def\csname langci@fl.mv-fineweb.4k.avg\endcsname{\ensuremath{-7.02}}
\expandafter\def\csname langci@fl.mv-fineweb.4k.avg.lo\endcsname{\ensuremath{-7.99}}
\expandafter\def\csname langci@fl.mv-fineweb.4k.avg.hi\endcsname{\ensuremath{-6.05}}
\expandafter\def\csname langci@fl.mv-fineweb.4k.avg.q\endcsname{\ensuremath{q < 0.001}}
\expandafter\def\csname langci@fl.comma-nemotron.4k.arc-c\endcsname{\ensuremath{-12.5}}
\expandafter\def\csname langci@fl.comma-nemotron.4k.arc-c.lo\endcsname{\ensuremath{-15.0}}
\expandafter\def\csname langci@fl.comma-nemotron.4k.arc-c.hi\endcsname{\ensuremath{-10.2}}
\expandafter\def\csname langci@fl.comma-nemotron.4k.arc-c.q\endcsname{\ensuremath{q < 0.001}}
\expandafter\def\csname langci@fl.comma-nemotron.4k.arc-e\endcsname{\ensuremath{-10.9}}
\expandafter\def\csname langci@fl.comma-nemotron.4k.arc-e.lo\endcsname{\ensuremath{-12.5}}
\expandafter\def\csname langci@fl.comma-nemotron.4k.arc-e.hi\endcsname{\ensuremath{-9.3}}
\expandafter\def\csname langci@fl.comma-nemotron.4k.arc-e.q\endcsname{\ensuremath{q < 0.001}}
\expandafter\def\csname langci@fl.comma-nemotron.4k.boolq\endcsname{\ensuremath{-4.1}}
\expandafter\def\csname langci@fl.comma-nemotron.4k.boolq.lo\endcsname{\ensuremath{-5.5}}
\expandafter\def\csname langci@fl.comma-nemotron.4k.boolq.hi\endcsname{\ensuremath{-2.6}}
\expandafter\def\csname langci@fl.comma-nemotron.4k.boolq.q\endcsname{\ensuremath{q < 0.001}}
\expandafter\def\csname langci@fl.comma-nemotron.4k.csqa\endcsname{\ensuremath{-10.0}}
\expandafter\def\csname langci@fl.comma-nemotron.4k.csqa.lo\endcsname{\ensuremath{-13.1}}
\expandafter\def\csname langci@fl.comma-nemotron.4k.csqa.hi\endcsname{\ensuremath{-6.8}}
\expandafter\def\csname langci@fl.comma-nemotron.4k.csqa.q\endcsname{\ensuremath{q < 0.001}}
\expandafter\def\csname langci@fl.comma-nemotron.4k.copa\endcsname{\ensuremath{-10.0}}
\expandafter\def\csname langci@fl.comma-nemotron.4k.copa.lo\endcsname{\ensuremath{-19.0}}
\expandafter\def\csname langci@fl.comma-nemotron.4k.copa.hi\endcsname{\ensuremath{-1.0}}
\expandafter\def\csname langci@fl.comma-nemotron.4k.copa.q\endcsname{\ensuremath{q = 0.045}}
\expandafter\def\csname langci@fl.comma-nemotron.4k.hellas\endcsname{\ensuremath{-13.4}}
\expandafter\def\csname langci@fl.comma-nemotron.4k.hellas.lo\endcsname{\ensuremath{-14.2}}
\expandafter\def\csname langci@fl.comma-nemotron.4k.hellas.hi\endcsname{\ensuremath{-12.6}}
\expandafter\def\csname langci@fl.comma-nemotron.4k.hellas.q\endcsname{\ensuremath{q < 0.001}}
\expandafter\def\csname langci@fl.comma-nemotron.4k.lambada\endcsname{\ensuremath{-4.2}}
\expandafter\def\csname langci@fl.comma-nemotron.4k.lambada.lo\endcsname{\ensuremath{-5.4}}
\expandafter\def\csname langci@fl.comma-nemotron.4k.lambada.hi\endcsname{\ensuremath{-3.0}}
\expandafter\def\csname langci@fl.comma-nemotron.4k.lambada.q\endcsname{\ensuremath{q < 0.001}}
\expandafter\def\csname langci@fl.comma-nemotron.4k.mmlu\endcsname{\ensuremath{-10.1}}
\expandafter\def\csname langci@fl.comma-nemotron.4k.mmlu.lo\endcsname{\ensuremath{-11.0}}
\expandafter\def\csname langci@fl.comma-nemotron.4k.mmlu.hi\endcsname{\ensuremath{-9.2}}
\expandafter\def\csname langci@fl.comma-nemotron.4k.mmlu.q\endcsname{\ensuremath{q < 0.001}}
\expandafter\def\csname langci@fl.comma-nemotron.4k.obqa\endcsname{\ensuremath{-2.4}}
\expandafter\def\csname langci@fl.comma-nemotron.4k.obqa.lo\endcsname{\ensuremath{-5.6}}
\expandafter\def\csname langci@fl.comma-nemotron.4k.obqa.hi\endcsname{\ensuremath{+0.8}}
\expandafter\def\csname langci@fl.comma-nemotron.4k.obqa.q\endcsname{\ensuremath{q = 0.186}}
\expandafter\def\csname langci@fl.comma-nemotron.4k.piqa\endcsname{\ensuremath{-6.4}}
\expandafter\def\csname langci@fl.comma-nemotron.4k.piqa.lo\endcsname{\ensuremath{-8.0}}
\expandafter\def\csname langci@fl.comma-nemotron.4k.piqa.hi\endcsname{\ensuremath{-4.7}}
\expandafter\def\csname langci@fl.comma-nemotron.4k.piqa.q\endcsname{\ensuremath{q < 0.001}}
\expandafter\def\csname langci@fl.comma-nemotron.4k.winog\endcsname{\ensuremath{-3.4}}
\expandafter\def\csname langci@fl.comma-nemotron.4k.winog.lo\endcsname{\ensuremath{-6.3}}
\expandafter\def\csname langci@fl.comma-nemotron.4k.winog.hi\endcsname{\ensuremath{-0.6}}
\expandafter\def\csname langci@fl.comma-nemotron.4k.winog.q\endcsname{\ensuremath{q = 0.029}}
\expandafter\def\csname langci@fl.comma-nemotron.4k.avg\endcsname{\ensuremath{-7.94}}
\expandafter\def\csname langci@fl.comma-nemotron.4k.avg.lo\endcsname{\ensuremath{-8.97}}
\expandafter\def\csname langci@fl.comma-nemotron.4k.avg.hi\endcsname{\ensuremath{-6.93}}
\expandafter\def\csname langci@fl.comma-nemotron.4k.avg.q\endcsname{\ensuremath{q < 0.001}}
\expandafter\def\csname langci@fl.comma-fineweb.4k.arc-c\endcsname{\ensuremath{-9.6}}
\expandafter\def\csname langci@fl.comma-fineweb.4k.arc-c.lo\endcsname{\ensuremath{-12.2}}
\expandafter\def\csname langci@fl.comma-fineweb.4k.arc-c.hi\endcsname{\ensuremath{-7.0}}
\expandafter\def\csname langci@fl.comma-fineweb.4k.arc-c.q\endcsname{\ensuremath{q < 0.001}}
\expandafter\def\csname langci@fl.comma-fineweb.4k.arc-e\endcsname{\ensuremath{-10.5}}
\expandafter\def\csname langci@fl.comma-fineweb.4k.arc-e.lo\endcsname{\ensuremath{-12.1}}
\expandafter\def\csname langci@fl.comma-fineweb.4k.arc-e.hi\endcsname{\ensuremath{-8.8}}
\expandafter\def\csname langci@fl.comma-fineweb.4k.arc-e.q\endcsname{\ensuremath{q < 0.001}}
\expandafter\def\csname langci@fl.comma-fineweb.4k.boolq\endcsname{\ensuremath{-2.0}}
\expandafter\def\csname langci@fl.comma-fineweb.4k.boolq.lo\endcsname{\ensuremath{-3.5}}
\expandafter\def\csname langci@fl.comma-fineweb.4k.boolq.hi\endcsname{\ensuremath{-0.5}}
\expandafter\def\csname langci@fl.comma-fineweb.4k.boolq.q\endcsname{\ensuremath{q = 0.017}}
\expandafter\def\csname langci@fl.comma-fineweb.4k.csqa\endcsname{\ensuremath{-3.6}}
\expandafter\def\csname langci@fl.comma-fineweb.4k.csqa.lo\endcsname{\ensuremath{-6.9}}
\expandafter\def\csname langci@fl.comma-fineweb.4k.csqa.hi\endcsname{\ensuremath{-0.5}}
\expandafter\def\csname langci@fl.comma-fineweb.4k.csqa.q\endcsname{\ensuremath{q = 0.032}}
\expandafter\def\csname langci@fl.comma-fineweb.4k.copa\endcsname{\ensuremath{-9.0}}
\expandafter\def\csname langci@fl.comma-fineweb.4k.copa.lo\endcsname{\ensuremath{-17.0}}
\expandafter\def\csname langci@fl.comma-fineweb.4k.copa.hi\endcsname{\ensuremath{-1.0}}
\expandafter\def\csname langci@fl.comma-fineweb.4k.copa.q\endcsname{\ensuremath{q = 0.043}}
\expandafter\def\csname langci@fl.comma-fineweb.4k.hellas\endcsname{\ensuremath{-9.9}}
\expandafter\def\csname langci@fl.comma-fineweb.4k.hellas.lo\endcsname{\ensuremath{-10.6}}
\expandafter\def\csname langci@fl.comma-fineweb.4k.hellas.hi\endcsname{\ensuremath{-9.2}}
\expandafter\def\csname langci@fl.comma-fineweb.4k.hellas.q\endcsname{\ensuremath{q < 0.001}}
\expandafter\def\csname langci@fl.comma-fineweb.4k.lambada\endcsname{\ensuremath{-1.2}}
\expandafter\def\csname langci@fl.comma-fineweb.4k.lambada.lo\endcsname{\ensuremath{-2.4}}
\expandafter\def\csname langci@fl.comma-fineweb.4k.lambada.hi\endcsname{\ensuremath{+0.1}}
\expandafter\def\csname langci@fl.comma-fineweb.4k.lambada.q\endcsname{\ensuremath{q = 0.074}}
\expandafter\def\csname langci@fl.comma-fineweb.4k.mmlu\endcsname{\ensuremath{-7.1}}
\expandafter\def\csname langci@fl.comma-fineweb.4k.mmlu.lo\endcsname{\ensuremath{-8.0}}
\expandafter\def\csname langci@fl.comma-fineweb.4k.mmlu.hi\endcsname{\ensuremath{-6.2}}
\expandafter\def\csname langci@fl.comma-fineweb.4k.mmlu.q\endcsname{\ensuremath{q < 0.001}}
\expandafter\def\csname langci@fl.comma-fineweb.4k.obqa\endcsname{\ensuremath{-6.8}}
\expandafter\def\csname langci@fl.comma-fineweb.4k.obqa.lo\endcsname{\ensuremath{-10.4}}
\expandafter\def\csname langci@fl.comma-fineweb.4k.obqa.hi\endcsname{\ensuremath{-3.4}}
\expandafter\def\csname langci@fl.comma-fineweb.4k.obqa.q\endcsname{\ensuremath{q < 0.001}}
\expandafter\def\csname langci@fl.comma-fineweb.4k.piqa\endcsname{\ensuremath{-5.7}}
\expandafter\def\csname langci@fl.comma-fineweb.4k.piqa.lo\endcsname{\ensuremath{-7.2}}
\expandafter\def\csname langci@fl.comma-fineweb.4k.piqa.hi\endcsname{\ensuremath{-4.0}}
\expandafter\def\csname langci@fl.comma-fineweb.4k.piqa.q\endcsname{\ensuremath{q < 0.001}}
\expandafter\def\csname langci@fl.comma-fineweb.4k.winog\endcsname{\ensuremath{-3.1}}
\expandafter\def\csname langci@fl.comma-fineweb.4k.winog.lo\endcsname{\ensuremath{-6.1}}
\expandafter\def\csname langci@fl.comma-fineweb.4k.winog.hi\endcsname{\ensuremath{-0.1}}
\expandafter\def\csname langci@fl.comma-fineweb.4k.winog.q\endcsname{\ensuremath{q = 0.054}}
\expandafter\def\csname langci@fl.comma-fineweb.4k.avg\endcsname{\ensuremath{-6.23}}
\expandafter\def\csname langci@fl.comma-fineweb.4k.avg.lo\endcsname{\ensuremath{-7.18}}
\expandafter\def\csname langci@fl.comma-fineweb.4k.avg.hi\endcsname{\ensuremath{-5.26}}
\expandafter\def\csname langci@fl.comma-fineweb.4k.avg.q\endcsname{\ensuremath{q < 0.001}}
\expandafter\def\csname langci@fl.mv-nonperm.4k.arc-c\endcsname{\ensuremath{+1.6}}
\expandafter\def\csname langci@fl.mv-nonperm.4k.arc-c.lo\endcsname{\ensuremath{-1.0}}
\expandafter\def\csname langci@fl.mv-nonperm.4k.arc-c.hi\endcsname{\ensuremath{+4.4}}
\expandafter\def\csname langci@fl.mv-nonperm.4k.arc-c.q\endcsname{\ensuremath{q = 0.418}}
\expandafter\def\csname langci@fl.mv-nonperm.4k.arc-e\endcsname{\ensuremath{+0.9}}
\expandafter\def\csname langci@fl.mv-nonperm.4k.arc-e.lo\endcsname{\ensuremath{-0.8}}
\expandafter\def\csname langci@fl.mv-nonperm.4k.arc-e.hi\endcsname{\ensuremath{+2.6}}
\expandafter\def\csname langci@fl.mv-nonperm.4k.arc-e.q\endcsname{\ensuremath{q = 0.472}}
\expandafter\def\csname langci@fl.mv-nonperm.4k.boolq\endcsname{\ensuremath{+1.6}}
\expandafter\def\csname langci@fl.mv-nonperm.4k.boolq.lo\endcsname{\ensuremath{-0.7}}
\expandafter\def\csname langci@fl.mv-nonperm.4k.boolq.hi\endcsname{\ensuremath{+3.9}}
\expandafter\def\csname langci@fl.mv-nonperm.4k.boolq.q\endcsname{\ensuremath{q = 0.335}}
\expandafter\def\csname langci@fl.mv-nonperm.4k.csqa\endcsname{\ensuremath{+4.9}}
\expandafter\def\csname langci@fl.mv-nonperm.4k.csqa.lo\endcsname{\ensuremath{+0.7}}
\expandafter\def\csname langci@fl.mv-nonperm.4k.csqa.hi\endcsname{\ensuremath{+8.5}}
\expandafter\def\csname langci@fl.mv-nonperm.4k.csqa.q\endcsname{\ensuremath{q = 0.055}}
\expandafter\def\csname langci@fl.mv-nonperm.4k.copa\endcsname{\ensuremath{+2.0}}
\expandafter\def\csname langci@fl.mv-nonperm.4k.copa.lo\endcsname{\ensuremath{-6.0}}
\expandafter\def\csname langci@fl.mv-nonperm.4k.copa.hi\endcsname{\ensuremath{+9.0}}
\expandafter\def\csname langci@fl.mv-nonperm.4k.copa.q\endcsname{\ensuremath{q = 0.742}}
\expandafter\def\csname langci@fl.mv-nonperm.4k.hellas\endcsname{\ensuremath{+4.5}}
\expandafter\def\csname langci@fl.mv-nonperm.4k.hellas.lo\endcsname{\ensuremath{+3.7}}
\expandafter\def\csname langci@fl.mv-nonperm.4k.hellas.hi\endcsname{\ensuremath{+5.2}}
\expandafter\def\csname langci@fl.mv-nonperm.4k.hellas.q\endcsname{\ensuremath{q = 0.002}}
\expandafter\def\csname langci@fl.mv-nonperm.4k.lambada\endcsname{\ensuremath{-2.3}}
\expandafter\def\csname langci@fl.mv-nonperm.4k.lambada.lo\endcsname{\ensuremath{-3.7}}
\expandafter\def\csname langci@fl.mv-nonperm.4k.lambada.hi\endcsname{\ensuremath{-0.9}}
\expandafter\def\csname langci@fl.mv-nonperm.4k.lambada.q\endcsname{\ensuremath{q = 0.002}}
\expandafter\def\csname langci@fl.mv-nonperm.4k.mmlu\endcsname{\ensuremath{+3.4}}
\expandafter\def\csname langci@fl.mv-nonperm.4k.mmlu.lo\endcsname{\ensuremath{+2.2}}
\expandafter\def\csname langci@fl.mv-nonperm.4k.mmlu.hi\endcsname{\ensuremath{+4.6}}
\expandafter\def\csname langci@fl.mv-nonperm.4k.mmlu.q\endcsname{\ensuremath{q = 0.002}}
\expandafter\def\csname langci@fl.mv-nonperm.4k.obqa\endcsname{\ensuremath{-0.8}}
\expandafter\def\csname langci@fl.mv-nonperm.4k.obqa.lo\endcsname{\ensuremath{-4.5}}
\expandafter\def\csname langci@fl.mv-nonperm.4k.obqa.hi\endcsname{\ensuremath{+3.0}}
\expandafter\def\csname langci@fl.mv-nonperm.4k.obqa.q\endcsname{\ensuremath{q = 0.773}}
\expandafter\def\csname langci@fl.mv-nonperm.4k.piqa\endcsname{\ensuremath{+0.6}}
\expandafter\def\csname langci@fl.mv-nonperm.4k.piqa.lo\endcsname{\ensuremath{-1.1}}
\expandafter\def\csname langci@fl.mv-nonperm.4k.piqa.hi\endcsname{\ensuremath{+2.3}}
\expandafter\def\csname langci@fl.mv-nonperm.4k.piqa.q\endcsname{\ensuremath{q = 0.597}}
\expandafter\def\csname langci@fl.mv-nonperm.4k.winog\endcsname{\ensuremath{+0.5}}
\expandafter\def\csname langci@fl.mv-nonperm.4k.winog.lo\endcsname{\ensuremath{-3.4}}
\expandafter\def\csname langci@fl.mv-nonperm.4k.winog.hi\endcsname{\ensuremath{+4.0}}
\expandafter\def\csname langci@fl.mv-nonperm.4k.winog.q\endcsname{\ensuremath{q = 0.850}}
\expandafter\def\csname langci@fl.mv-nonperm.4k.avg\endcsname{\ensuremath{+1.53}}
\expandafter\def\csname langci@fl.mv-nonperm.4k.avg.lo\endcsname{\ensuremath{+0.47}}
\expandafter\def\csname langci@fl.mv-nonperm.4k.avg.hi\endcsname{\ensuremath{+2.50}}
\expandafter\def\csname langci@fl.mv-nonperm.4k.avg.q\endcsname{\ensuremath{q = 0.010}}
\expandafter\def\csname langci@fl.comma-nonperm.4k.arc-c\endcsname{\ensuremath{+3.2}}
\expandafter\def\csname langci@fl.comma-nonperm.4k.arc-c.lo\endcsname{\ensuremath{+0.3}}
\expandafter\def\csname langci@fl.comma-nonperm.4k.arc-c.hi\endcsname{\ensuremath{+6.2}}
\expandafter\def\csname langci@fl.comma-nonperm.4k.arc-c.q\endcsname{\ensuremath{q = 0.067}}
\expandafter\def\csname langci@fl.comma-nonperm.4k.arc-e\endcsname{\ensuremath{+5.1}}
\expandafter\def\csname langci@fl.comma-nonperm.4k.arc-e.lo\endcsname{\ensuremath{+3.2}}
\expandafter\def\csname langci@fl.comma-nonperm.4k.arc-e.hi\endcsname{\ensuremath{+7.0}}
\expandafter\def\csname langci@fl.comma-nonperm.4k.arc-e.q\endcsname{\ensuremath{q = 0.002}}
\expandafter\def\csname langci@fl.comma-nonperm.4k.boolq\endcsname{\ensuremath{+4.9}}
\expandafter\def\csname langci@fl.comma-nonperm.4k.boolq.lo\endcsname{\ensuremath{+2.5}}
\expandafter\def\csname langci@fl.comma-nonperm.4k.boolq.hi\endcsname{\ensuremath{+7.4}}
\expandafter\def\csname langci@fl.comma-nonperm.4k.boolq.q\endcsname{\ensuremath{q = 0.002}}
\expandafter\def\csname langci@fl.comma-nonperm.4k.csqa\endcsname{\ensuremath{+7.7}}
\expandafter\def\csname langci@fl.comma-nonperm.4k.csqa.lo\endcsname{\ensuremath{+3.8}}
\expandafter\def\csname langci@fl.comma-nonperm.4k.csqa.hi\endcsname{\ensuremath{+11.4}}
\expandafter\def\csname langci@fl.comma-nonperm.4k.csqa.q\endcsname{\ensuremath{q = 0.002}}
\expandafter\def\csname langci@fl.comma-nonperm.4k.copa\endcsname{\ensuremath{+4.0}}
\expandafter\def\csname langci@fl.comma-nonperm.4k.copa.lo\endcsname{\ensuremath{-4.5}}
\expandafter\def\csname langci@fl.comma-nonperm.4k.copa.hi\endcsname{\ensuremath{+12.0}}
\expandafter\def\csname langci@fl.comma-nonperm.4k.copa.q\endcsname{\ensuremath{q = 0.513}}
\expandafter\def\csname langci@fl.comma-nonperm.4k.hellas\endcsname{\ensuremath{+4.1}}
\expandafter\def\csname langci@fl.comma-nonperm.4k.hellas.lo\endcsname{\ensuremath{+3.4}}
\expandafter\def\csname langci@fl.comma-nonperm.4k.hellas.hi\endcsname{\ensuremath{+4.8}}
\expandafter\def\csname langci@fl.comma-nonperm.4k.hellas.q\endcsname{\ensuremath{q = 0.002}}
\expandafter\def\csname langci@fl.comma-nonperm.4k.lambada\endcsname{\ensuremath{-0.4}}
\expandafter\def\csname langci@fl.comma-nonperm.4k.lambada.lo\endcsname{\ensuremath{-1.8}}
\expandafter\def\csname langci@fl.comma-nonperm.4k.lambada.hi\endcsname{\ensuremath{+1.0}}
\expandafter\def\csname langci@fl.comma-nonperm.4k.lambada.q\endcsname{\ensuremath{q = 0.742}}
\expandafter\def\csname langci@fl.comma-nonperm.4k.mmlu\endcsname{\ensuremath{+1.1}}
\expandafter\def\csname langci@fl.comma-nonperm.4k.mmlu.lo\endcsname{\ensuremath{+0.0}}
\expandafter\def\csname langci@fl.comma-nonperm.4k.mmlu.hi\endcsname{\ensuremath{+2.3}}
\expandafter\def\csname langci@fl.comma-nonperm.4k.mmlu.q\endcsname{\ensuremath{q = 0.133}}
\expandafter\def\csname langci@fl.comma-nonperm.4k.obqa\endcsname{\ensuremath{+5.0}}
\expandafter\def\csname langci@fl.comma-nonperm.4k.obqa.lo\endcsname{\ensuremath{+1.6}}
\expandafter\def\csname langci@fl.comma-nonperm.4k.obqa.hi\endcsname{\ensuremath{+8.6}}
\expandafter\def\csname langci@fl.comma-nonperm.4k.obqa.q\endcsname{\ensuremath{q = 0.013}}
\expandafter\def\csname langci@fl.comma-nonperm.4k.piqa\endcsname{\ensuremath{+0.7}}
\expandafter\def\csname langci@fl.comma-nonperm.4k.piqa.lo\endcsname{\ensuremath{-0.9}}
\expandafter\def\csname langci@fl.comma-nonperm.4k.piqa.hi\endcsname{\ensuremath{+2.5}}
\expandafter\def\csname langci@fl.comma-nonperm.4k.piqa.q\endcsname{\ensuremath{q = 0.519}}
\expandafter\def\csname langci@fl.comma-nonperm.4k.winog\endcsname{\ensuremath{+1.2}}
\expandafter\def\csname langci@fl.comma-nonperm.4k.winog.lo\endcsname{\ensuremath{-2.4}}
\expandafter\def\csname langci@fl.comma-nonperm.4k.winog.hi\endcsname{\ensuremath{+4.8}}
\expandafter\def\csname langci@fl.comma-nonperm.4k.winog.q\endcsname{\ensuremath{q = 0.654}}
\expandafter\def\csname langci@fl.comma-nonperm.4k.avg\endcsname{\ensuremath{+3.33}}
\expandafter\def\csname langci@fl.comma-nonperm.4k.avg.lo\endcsname{\ensuremath{+2.33}}
\expandafter\def\csname langci@fl.comma-nonperm.4k.avg.hi\endcsname{\ensuremath{+4.35}}
\expandafter\def\csname langci@fl.comma-nonperm.4k.avg.q\endcsname{\ensuremath{q = 0.001}}
\expandafter\def\csname langci@fl.mv.16k.arc-c\endcsname{\ensuremath{+2.7}}
\expandafter\def\csname langci@fl.mv.16k.arc-c.lo\endcsname{\ensuremath{+0.3}}
\expandafter\def\csname langci@fl.mv.16k.arc-c.hi\endcsname{\ensuremath{+5.2}}
\expandafter\def\csname langci@fl.mv.16k.arc-c.q\endcsname{\ensuremath{q = 0.054}}
\expandafter\def\csname langci@fl.mv.16k.arc-e\endcsname{\ensuremath{+2.9}}
\expandafter\def\csname langci@fl.mv.16k.arc-e.lo\endcsname{\ensuremath{+1.3}}
\expandafter\def\csname langci@fl.mv.16k.arc-e.hi\endcsname{\ensuremath{+4.4}}
\expandafter\def\csname langci@fl.mv.16k.arc-e.q\endcsname{\ensuremath{q = 0.001}}
\expandafter\def\csname langci@fl.mv.16k.boolq\endcsname{\ensuremath{+10.7}}
\expandafter\def\csname langci@fl.mv.16k.boolq.lo\endcsname{\ensuremath{+8.9}}
\expandafter\def\csname langci@fl.mv.16k.boolq.hi\endcsname{\ensuremath{+12.4}}
\expandafter\def\csname langci@fl.mv.16k.boolq.q\endcsname{\ensuremath{q = 0.001}}
\expandafter\def\csname langci@fl.mv.16k.csqa\endcsname{\ensuremath{+26.3}}
\expandafter\def\csname langci@fl.mv.16k.csqa.lo\endcsname{\ensuremath{+22.5}}
\expandafter\def\csname langci@fl.mv.16k.csqa.hi\endcsname{\ensuremath{+29.9}}
\expandafter\def\csname langci@fl.mv.16k.csqa.q\endcsname{\ensuremath{q = 0.001}}
\expandafter\def\csname langci@fl.mv.16k.copa\endcsname{\ensuremath{-9.0}}
\expandafter\def\csname langci@fl.mv.16k.copa.lo\endcsname{\ensuremath{-16.0}}
\expandafter\def\csname langci@fl.mv.16k.copa.hi\endcsname{\ensuremath{-3.0}}
\expandafter\def\csname langci@fl.mv.16k.copa.q\endcsname{\ensuremath{q = 0.021}}
\expandafter\def\csname langci@fl.mv.16k.hellas\endcsname{\ensuremath{+2.1}}
\expandafter\def\csname langci@fl.mv.16k.hellas.lo\endcsname{\ensuremath{+1.4}}
\expandafter\def\csname langci@fl.mv.16k.hellas.hi\endcsname{\ensuremath{+2.8}}
\expandafter\def\csname langci@fl.mv.16k.hellas.q\endcsname{\ensuremath{q = 0.001}}
\expandafter\def\csname langci@fl.mv.16k.lambada\endcsname{\ensuremath{-2.5}}
\expandafter\def\csname langci@fl.mv.16k.lambada.lo\endcsname{\ensuremath{-3.6}}
\expandafter\def\csname langci@fl.mv.16k.lambada.hi\endcsname{\ensuremath{-1.3}}
\expandafter\def\csname langci@fl.mv.16k.lambada.q\endcsname{\ensuremath{q = 0.001}}
\expandafter\def\csname langci@fl.mv.16k.mmlu\endcsname{\ensuremath{+15.0}}
\expandafter\def\csname langci@fl.mv.16k.mmlu.lo\endcsname{\ensuremath{+14.1}}
\expandafter\def\csname langci@fl.mv.16k.mmlu.hi\endcsname{\ensuremath{+16.0}}
\expandafter\def\csname langci@fl.mv.16k.mmlu.q\endcsname{\ensuremath{q = 0.001}}
\expandafter\def\csname langci@fl.mv.16k.obqa\endcsname{\ensuremath{-2.8}}
\expandafter\def\csname langci@fl.mv.16k.obqa.lo\endcsname{\ensuremath{-5.8}}
\expandafter\def\csname langci@fl.mv.16k.obqa.hi\endcsname{\ensuremath{+0.4}}
\expandafter\def\csname langci@fl.mv.16k.obqa.q\endcsname{\ensuremath{q = 0.147}}
\expandafter\def\csname langci@fl.mv.16k.piqa\endcsname{\ensuremath{-0.1}}
\expandafter\def\csname langci@fl.mv.16k.piqa.lo\endcsname{\ensuremath{-1.5}}
\expandafter\def\csname langci@fl.mv.16k.piqa.hi\endcsname{\ensuremath{+1.4}}
\expandafter\def\csname langci@fl.mv.16k.piqa.q\endcsname{\ensuremath{q = 0.995}}
\expandafter\def\csname langci@fl.mv.16k.winog\endcsname{\ensuremath{+0.0}}
\expandafter\def\csname langci@fl.mv.16k.winog.lo\endcsname{\ensuremath{-3.0}}
\expandafter\def\csname langci@fl.mv.16k.winog.hi\endcsname{\ensuremath{+3.2}}
\expandafter\def\csname langci@fl.mv.16k.winog.q\endcsname{\ensuremath{q = 0.995}}
\expandafter\def\csname langci@fl.mv.16k.avg\endcsname{\ensuremath{+4.12}}
\expandafter\def\csname langci@fl.mv.16k.avg.lo\endcsname{\ensuremath{+3.26}}
\expandafter\def\csname langci@fl.mv.16k.avg.hi\endcsname{\ensuremath{+4.99}}
\expandafter\def\csname langci@fl.mv.16k.avg.q\endcsname{\ensuremath{q < 0.001}}
\expandafter\def\csname langci@fl.comma.16k.arc-c\endcsname{\ensuremath{+2.2}}
\expandafter\def\csname langci@fl.comma.16k.arc-c.lo\endcsname{\ensuremath{-0.3}}
\expandafter\def\csname langci@fl.comma.16k.arc-c.hi\endcsname{\ensuremath{+4.7}}
\expandafter\def\csname langci@fl.comma.16k.arc-c.q\endcsname{\ensuremath{q = 0.147}}
\expandafter\def\csname langci@fl.comma.16k.arc-e\endcsname{\ensuremath{+3.7}}
\expandafter\def\csname langci@fl.comma.16k.arc-e.lo\endcsname{\ensuremath{+2.1}}
\expandafter\def\csname langci@fl.comma.16k.arc-e.hi\endcsname{\ensuremath{+5.3}}
\expandafter\def\csname langci@fl.comma.16k.arc-e.q\endcsname{\ensuremath{q = 0.001}}
\expandafter\def\csname langci@fl.comma.16k.boolq\endcsname{\ensuremath{+14.3}}
\expandafter\def\csname langci@fl.comma.16k.boolq.lo\endcsname{\ensuremath{+12.4}}
\expandafter\def\csname langci@fl.comma.16k.boolq.hi\endcsname{\ensuremath{+16.1}}
\expandafter\def\csname langci@fl.comma.16k.boolq.q\endcsname{\ensuremath{q = 0.001}}
\expandafter\def\csname langci@fl.comma.16k.csqa\endcsname{\ensuremath{+26.2}}
\expandafter\def\csname langci@fl.comma.16k.csqa.lo\endcsname{\ensuremath{+22.6}}
\expandafter\def\csname langci@fl.comma.16k.csqa.hi\endcsname{\ensuremath{+29.7}}
\expandafter\def\csname langci@fl.comma.16k.csqa.q\endcsname{\ensuremath{q = 0.001}}
\expandafter\def\csname langci@fl.comma.16k.copa\endcsname{\ensuremath{-3.0}}
\expandafter\def\csname langci@fl.comma.16k.copa.lo\endcsname{\ensuremath{-9.0}}
\expandafter\def\csname langci@fl.comma.16k.copa.hi\endcsname{\ensuremath{+3.0}}
\expandafter\def\csname langci@fl.comma.16k.copa.q\endcsname{\ensuremath{q = 0.523}}
\expandafter\def\csname langci@fl.comma.16k.hellas\endcsname{\ensuremath{+1.2}}
\expandafter\def\csname langci@fl.comma.16k.hellas.lo\endcsname{\ensuremath{+0.5}}
\expandafter\def\csname langci@fl.comma.16k.hellas.hi\endcsname{\ensuremath{+1.9}}
\expandafter\def\csname langci@fl.comma.16k.hellas.q\endcsname{\ensuremath{q = 0.001}}
\expandafter\def\csname langci@fl.comma.16k.lambada\endcsname{\ensuremath{-3.6}}
\expandafter\def\csname langci@fl.comma.16k.lambada.lo\endcsname{\ensuremath{-4.8}}
\expandafter\def\csname langci@fl.comma.16k.lambada.hi\endcsname{\ensuremath{-2.3}}
\expandafter\def\csname langci@fl.comma.16k.lambada.q\endcsname{\ensuremath{q = 0.001}}
\expandafter\def\csname langci@fl.comma.16k.mmlu\endcsname{\ensuremath{+13.6}}
\expandafter\def\csname langci@fl.comma.16k.mmlu.lo\endcsname{\ensuremath{+12.5}}
\expandafter\def\csname langci@fl.comma.16k.mmlu.hi\endcsname{\ensuremath{+14.7}}
\expandafter\def\csname langci@fl.comma.16k.mmlu.q\endcsname{\ensuremath{q = 0.001}}
\expandafter\def\csname langci@fl.comma.16k.obqa\endcsname{\ensuremath{+2.2}}
\expandafter\def\csname langci@fl.comma.16k.obqa.lo\endcsname{\ensuremath{-0.8}}
\expandafter\def\csname langci@fl.comma.16k.obqa.hi\endcsname{\ensuremath{+5.2}}
\expandafter\def\csname langci@fl.comma.16k.obqa.q\endcsname{\ensuremath{q = 0.259}}
\expandafter\def\csname langci@fl.comma.16k.piqa\endcsname{\ensuremath{-1.1}}
\expandafter\def\csname langci@fl.comma.16k.piqa.lo\endcsname{\ensuremath{-2.7}}
\expandafter\def\csname langci@fl.comma.16k.piqa.hi\endcsname{\ensuremath{+0.5}}
\expandafter\def\csname langci@fl.comma.16k.piqa.q\endcsname{\ensuremath{q = 0.257}}
\expandafter\def\csname langci@fl.comma.16k.winog\endcsname{\ensuremath{-1.5}}
\expandafter\def\csname langci@fl.comma.16k.winog.lo\endcsname{\ensuremath{-4.3}}
\expandafter\def\csname langci@fl.comma.16k.winog.hi\endcsname{\ensuremath{+1.3}}
\expandafter\def\csname langci@fl.comma.16k.winog.q\endcsname{\ensuremath{q = 0.402}}
\expandafter\def\csname langci@fl.comma.16k.avg\endcsname{\ensuremath{+4.93}}
\expandafter\def\csname langci@fl.comma.16k.avg.lo\endcsname{\ensuremath{+4.09}}
\expandafter\def\csname langci@fl.comma.16k.avg.hi\endcsname{\ensuremath{+5.75}}
\expandafter\def\csname langci@fl.comma.16k.avg.q\endcsname{\ensuremath{q < 0.001}}
\expandafter\def\csname langci@fl.nemotron.16k.arc-c\endcsname{\ensuremath{+0.3}}
\expandafter\def\csname langci@fl.nemotron.16k.arc-c.lo\endcsname{\ensuremath{-1.8}}
\expandafter\def\csname langci@fl.nemotron.16k.arc-c.hi\endcsname{\ensuremath{+2.3}}
\expandafter\def\csname langci@fl.nemotron.16k.arc-c.q\endcsname{\ensuremath{q = 0.941}}
\expandafter\def\csname langci@fl.nemotron.16k.arc-e\endcsname{\ensuremath{+0.6}}
\expandafter\def\csname langci@fl.nemotron.16k.arc-e.lo\endcsname{\ensuremath{-0.7}}
\expandafter\def\csname langci@fl.nemotron.16k.arc-e.hi\endcsname{\ensuremath{+1.9}}
\expandafter\def\csname langci@fl.nemotron.16k.arc-e.q\endcsname{\ensuremath{q = 0.472}}
\expandafter\def\csname langci@fl.nemotron.16k.boolq\endcsname{\ensuremath{+2.4}}
\expandafter\def\csname langci@fl.nemotron.16k.boolq.lo\endcsname{\ensuremath{+0.9}}
\expandafter\def\csname langci@fl.nemotron.16k.boolq.hi\endcsname{\ensuremath{+4.0}}
\expandafter\def\csname langci@fl.nemotron.16k.boolq.q\endcsname{\ensuremath{q = 0.014}}
\expandafter\def\csname langci@fl.nemotron.16k.csqa\endcsname{\ensuremath{+11.1}}
\expandafter\def\csname langci@fl.nemotron.16k.csqa.lo\endcsname{\ensuremath{+7.9}}
\expandafter\def\csname langci@fl.nemotron.16k.csqa.hi\endcsname{\ensuremath{+14.2}}
\expandafter\def\csname langci@fl.nemotron.16k.csqa.q\endcsname{\ensuremath{q = 0.001}}
\expandafter\def\csname langci@fl.nemotron.16k.copa\endcsname{\ensuremath{-2.0}}
\expandafter\def\csname langci@fl.nemotron.16k.copa.lo\endcsname{\ensuremath{-9.0}}
\expandafter\def\csname langci@fl.nemotron.16k.copa.hi\endcsname{\ensuremath{+5.0}}
\expandafter\def\csname langci@fl.nemotron.16k.copa.q\endcsname{\ensuremath{q = 0.764}}
\expandafter\def\csname langci@fl.nemotron.16k.hellas\endcsname{\ensuremath{-2.3}}
\expandafter\def\csname langci@fl.nemotron.16k.hellas.lo\endcsname{\ensuremath{-2.9}}
\expandafter\def\csname langci@fl.nemotron.16k.hellas.hi\endcsname{\ensuremath{-1.8}}
\expandafter\def\csname langci@fl.nemotron.16k.hellas.q\endcsname{\ensuremath{q = 0.001}}
\expandafter\def\csname langci@fl.nemotron.16k.lambada\endcsname{\ensuremath{-1.6}}
\expandafter\def\csname langci@fl.nemotron.16k.lambada.lo\endcsname{\ensuremath{-2.7}}
\expandafter\def\csname langci@fl.nemotron.16k.lambada.hi\endcsname{\ensuremath{-0.5}}
\expandafter\def\csname langci@fl.nemotron.16k.lambada.q\endcsname{\ensuremath{q = 0.010}}
\expandafter\def\csname langci@fl.nemotron.16k.mmlu\endcsname{\ensuremath{+3.0}}
\expandafter\def\csname langci@fl.nemotron.16k.mmlu.lo\endcsname{\ensuremath{+2.1}}
\expandafter\def\csname langci@fl.nemotron.16k.mmlu.hi\endcsname{\ensuremath{+3.8}}
\expandafter\def\csname langci@fl.nemotron.16k.mmlu.q\endcsname{\ensuremath{q = 0.001}}
\expandafter\def\csname langci@fl.nemotron.16k.obqa\endcsname{\ensuremath{-3.6}}
\expandafter\def\csname langci@fl.nemotron.16k.obqa.lo\endcsname{\ensuremath{-6.8}}
\expandafter\def\csname langci@fl.nemotron.16k.obqa.hi\endcsname{\ensuremath{-0.8}}
\expandafter\def\csname langci@fl.nemotron.16k.obqa.q\endcsname{\ensuremath{q = 0.024}}
\expandafter\def\csname langci@fl.nemotron.16k.piqa\endcsname{\ensuremath{-0.3}}
\expandafter\def\csname langci@fl.nemotron.16k.piqa.lo\endcsname{\ensuremath{-1.6}}
\expandafter\def\csname langci@fl.nemotron.16k.piqa.hi\endcsname{\ensuremath{+1.1}}
\expandafter\def\csname langci@fl.nemotron.16k.piqa.q\endcsname{\ensuremath{q = 0.837}}
\expandafter\def\csname langci@fl.nemotron.16k.winog\endcsname{\ensuremath{-1.8}}
\expandafter\def\csname langci@fl.nemotron.16k.winog.lo\endcsname{\ensuremath{-4.3}}
\expandafter\def\csname langci@fl.nemotron.16k.winog.hi\endcsname{\ensuremath{+0.7}}
\expandafter\def\csname langci@fl.nemotron.16k.winog.q\endcsname{\ensuremath{q = 0.265}}
\expandafter\def\csname langci@fl.nemotron.16k.avg\endcsname{\ensuremath{+0.51}}
\expandafter\def\csname langci@fl.nemotron.16k.avg.lo\endcsname{\ensuremath{-0.38}}
\expandafter\def\csname langci@fl.nemotron.16k.avg.hi\endcsname{\ensuremath{+1.34}}
\expandafter\def\csname langci@fl.nemotron.16k.avg.q\endcsname{\ensuremath{q = 0.258}}
\expandafter\def\csname langci@fl.fineweb.16k.arc-c\endcsname{\ensuremath{+2.0}}
\expandafter\def\csname langci@fl.fineweb.16k.arc-c.lo\endcsname{\ensuremath{-0.2}}
\expandafter\def\csname langci@fl.fineweb.16k.arc-c.hi\endcsname{\ensuremath{+4.4}}
\expandafter\def\csname langci@fl.fineweb.16k.arc-c.q\endcsname{\ensuremath{q = 0.129}}
\expandafter\def\csname langci@fl.fineweb.16k.arc-e\endcsname{\ensuremath{+0.8}}
\expandafter\def\csname langci@fl.fineweb.16k.arc-e.lo\endcsname{\ensuremath{-0.5}}
\expandafter\def\csname langci@fl.fineweb.16k.arc-e.hi\endcsname{\ensuremath{+2.1}}
\expandafter\def\csname langci@fl.fineweb.16k.arc-e.q\endcsname{\ensuremath{q = 0.364}}
\expandafter\def\csname langci@fl.fineweb.16k.boolq\endcsname{\ensuremath{+7.6}}
\expandafter\def\csname langci@fl.fineweb.16k.boolq.lo\endcsname{\ensuremath{+5.7}}
\expandafter\def\csname langci@fl.fineweb.16k.boolq.hi\endcsname{\ensuremath{+9.4}}
\expandafter\def\csname langci@fl.fineweb.16k.boolq.q\endcsname{\ensuremath{q = 0.001}}
\expandafter\def\csname langci@fl.fineweb.16k.csqa\endcsname{\ensuremath{+35.5}}
\expandafter\def\csname langci@fl.fineweb.16k.csqa.lo\endcsname{\ensuremath{+32.1}}
\expandafter\def\csname langci@fl.fineweb.16k.csqa.hi\endcsname{\ensuremath{+38.9}}
\expandafter\def\csname langci@fl.fineweb.16k.csqa.q\endcsname{\ensuremath{q = 0.001}}
\expandafter\def\csname langci@fl.fineweb.16k.copa\endcsname{\ensuremath{-2.0}}
\expandafter\def\csname langci@fl.fineweb.16k.copa.lo\endcsname{\ensuremath{-7.0}}
\expandafter\def\csname langci@fl.fineweb.16k.copa.hi\endcsname{\ensuremath{+2.0}}
\expandafter\def\csname langci@fl.fineweb.16k.copa.q\endcsname{\ensuremath{q = 0.652}}
\expandafter\def\csname langci@fl.fineweb.16k.hellas\endcsname{\ensuremath{-2.2}}
\expandafter\def\csname langci@fl.fineweb.16k.hellas.lo\endcsname{\ensuremath{-2.8}}
\expandafter\def\csname langci@fl.fineweb.16k.hellas.hi\endcsname{\ensuremath{-1.5}}
\expandafter\def\csname langci@fl.fineweb.16k.hellas.q\endcsname{\ensuremath{q = 0.001}}
\expandafter\def\csname langci@fl.fineweb.16k.lambada\endcsname{\ensuremath{-1.5}}
\expandafter\def\csname langci@fl.fineweb.16k.lambada.lo\endcsname{\ensuremath{-2.7}}
\expandafter\def\csname langci@fl.fineweb.16k.lambada.hi\endcsname{\ensuremath{-0.3}}
\expandafter\def\csname langci@fl.fineweb.16k.lambada.q\endcsname{\ensuremath{q = 0.026}}
\expandafter\def\csname langci@fl.fineweb.16k.mmlu\endcsname{\ensuremath{+19.5}}
\expandafter\def\csname langci@fl.fineweb.16k.mmlu.lo\endcsname{\ensuremath{+18.5}}
\expandafter\def\csname langci@fl.fineweb.16k.mmlu.hi\endcsname{\ensuremath{+20.6}}
\expandafter\def\csname langci@fl.fineweb.16k.mmlu.q\endcsname{\ensuremath{q = 0.001}}
\expandafter\def\csname langci@fl.fineweb.16k.obqa\endcsname{\ensuremath{-1.0}}
\expandafter\def\csname langci@fl.fineweb.16k.obqa.lo\endcsname{\ensuremath{-4.2}}
\expandafter\def\csname langci@fl.fineweb.16k.obqa.hi\endcsname{\ensuremath{+2.0}}
\expandafter\def\csname langci@fl.fineweb.16k.obqa.q\endcsname{\ensuremath{q = 0.710}}
\expandafter\def\csname langci@fl.fineweb.16k.piqa\endcsname{\ensuremath{+0.1}}
\expandafter\def\csname langci@fl.fineweb.16k.piqa.lo\endcsname{\ensuremath{-1.3}}
\expandafter\def\csname langci@fl.fineweb.16k.piqa.hi\endcsname{\ensuremath{+1.5}}
\expandafter\def\csname langci@fl.fineweb.16k.piqa.q\endcsname{\ensuremath{q = 0.995}}
\expandafter\def\csname langci@fl.fineweb.16k.winog\endcsname{\ensuremath{-0.9}}
\expandafter\def\csname langci@fl.fineweb.16k.winog.lo\endcsname{\ensuremath{-3.7}}
\expandafter\def\csname langci@fl.fineweb.16k.winog.hi\endcsname{\ensuremath{+1.9}}
\expandafter\def\csname langci@fl.fineweb.16k.winog.q\endcsname{\ensuremath{q = 0.620}}
\expandafter\def\csname langci@fl.fineweb.16k.avg\endcsname{\ensuremath{+5.27}}
\expandafter\def\csname langci@fl.fineweb.16k.avg.lo\endcsname{\ensuremath{+4.51}}
\expandafter\def\csname langci@fl.fineweb.16k.avg.hi\endcsname{\ensuremath{+6.01}}
\expandafter\def\csname langci@fl.fineweb.16k.avg.q\endcsname{\ensuremath{q < 0.001}}
\expandafter\def\csname langci@fl.mv-nemotron.16k.arc-c\endcsname{\ensuremath{-10.7}}
\expandafter\def\csname langci@fl.mv-nemotron.16k.arc-c.lo\endcsname{\ensuremath{-13.1}}
\expandafter\def\csname langci@fl.mv-nemotron.16k.arc-c.hi\endcsname{\ensuremath{-8.2}}
\expandafter\def\csname langci@fl.mv-nemotron.16k.arc-c.q\endcsname{\ensuremath{q < 0.001}}
\expandafter\def\csname langci@fl.mv-nemotron.16k.arc-e\endcsname{\ensuremath{-9.9}}
\expandafter\def\csname langci@fl.mv-nemotron.16k.arc-e.lo\endcsname{\ensuremath{-11.5}}
\expandafter\def\csname langci@fl.mv-nemotron.16k.arc-e.hi\endcsname{\ensuremath{-8.4}}
\expandafter\def\csname langci@fl.mv-nemotron.16k.arc-e.q\endcsname{\ensuremath{q < 0.001}}
\expandafter\def\csname langci@fl.mv-nemotron.16k.boolq\endcsname{\ensuremath{-6.9}}
\expandafter\def\csname langci@fl.mv-nemotron.16k.boolq.lo\endcsname{\ensuremath{-8.5}}
\expandafter\def\csname langci@fl.mv-nemotron.16k.boolq.hi\endcsname{\ensuremath{-5.3}}
\expandafter\def\csname langci@fl.mv-nemotron.16k.boolq.q\endcsname{\ensuremath{q < 0.001}}
\expandafter\def\csname langci@fl.mv-nemotron.16k.csqa\endcsname{\ensuremath{-12.9}}
\expandafter\def\csname langci@fl.mv-nemotron.16k.csqa.lo\endcsname{\ensuremath{-15.9}}
\expandafter\def\csname langci@fl.mv-nemotron.16k.csqa.hi\endcsname{\ensuremath{-9.8}}
\expandafter\def\csname langci@fl.mv-nemotron.16k.csqa.q\endcsname{\ensuremath{q < 0.001}}
\expandafter\def\csname langci@fl.mv-nemotron.16k.copa\endcsname{\ensuremath{-14.0}}
\expandafter\def\csname langci@fl.mv-nemotron.16k.copa.lo\endcsname{\ensuremath{-22.0}}
\expandafter\def\csname langci@fl.mv-nemotron.16k.copa.hi\endcsname{\ensuremath{-6.0}}
\expandafter\def\csname langci@fl.mv-nemotron.16k.copa.q\endcsname{\ensuremath{q = 0.002}}
\expandafter\def\csname langci@fl.mv-nemotron.16k.hellas\endcsname{\ensuremath{-14.6}}
\expandafter\def\csname langci@fl.mv-nemotron.16k.hellas.lo\endcsname{\ensuremath{-15.3}}
\expandafter\def\csname langci@fl.mv-nemotron.16k.hellas.hi\endcsname{\ensuremath{-13.8}}
\expandafter\def\csname langci@fl.mv-nemotron.16k.hellas.q\endcsname{\ensuremath{q < 0.001}}
\expandafter\def\csname langci@fl.mv-nemotron.16k.lambada\endcsname{\ensuremath{-9.1}}
\expandafter\def\csname langci@fl.mv-nemotron.16k.lambada.lo\endcsname{\ensuremath{-10.3}}
\expandafter\def\csname langci@fl.mv-nemotron.16k.lambada.hi\endcsname{\ensuremath{-7.9}}
\expandafter\def\csname langci@fl.mv-nemotron.16k.lambada.q\endcsname{\ensuremath{q < 0.001}}
\expandafter\def\csname langci@fl.mv-nemotron.16k.mmlu\endcsname{\ensuremath{-8.4}}
\expandafter\def\csname langci@fl.mv-nemotron.16k.mmlu.lo\endcsname{\ensuremath{-9.3}}
\expandafter\def\csname langci@fl.mv-nemotron.16k.mmlu.hi\endcsname{\ensuremath{-7.5}}
\expandafter\def\csname langci@fl.mv-nemotron.16k.mmlu.q\endcsname{\ensuremath{q < 0.001}}
\expandafter\def\csname langci@fl.mv-nemotron.16k.obqa\endcsname{\ensuremath{-6.4}}
\expandafter\def\csname langci@fl.mv-nemotron.16k.obqa.lo\endcsname{\ensuremath{-9.8}}
\expandafter\def\csname langci@fl.mv-nemotron.16k.obqa.hi\endcsname{\ensuremath{-3.0}}
\expandafter\def\csname langci@fl.mv-nemotron.16k.obqa.q\endcsname{\ensuremath{q < 0.001}}
\expandafter\def\csname langci@fl.mv-nemotron.16k.piqa\endcsname{\ensuremath{-8.1}}
\expandafter\def\csname langci@fl.mv-nemotron.16k.piqa.lo\endcsname{\ensuremath{-9.9}}
\expandafter\def\csname langci@fl.mv-nemotron.16k.piqa.hi\endcsname{\ensuremath{-6.3}}
\expandafter\def\csname langci@fl.mv-nemotron.16k.piqa.q\endcsname{\ensuremath{q < 0.001}}
\expandafter\def\csname langci@fl.mv-nemotron.16k.winog\endcsname{\ensuremath{-4.9}}
\expandafter\def\csname langci@fl.mv-nemotron.16k.winog.lo\endcsname{\ensuremath{-7.8}}
\expandafter\def\csname langci@fl.mv-nemotron.16k.winog.hi\endcsname{\ensuremath{-1.7}}
\expandafter\def\csname langci@fl.mv-nemotron.16k.winog.q\endcsname{\ensuremath{q = 0.003}}
\expandafter\def\csname langci@fl.mv-nemotron.16k.avg\endcsname{\ensuremath{-9.62}}
\expandafter\def\csname langci@fl.mv-nemotron.16k.avg.lo\endcsname{\ensuremath{-10.56}}
\expandafter\def\csname langci@fl.mv-nemotron.16k.avg.hi\endcsname{\ensuremath{-8.65}}
\expandafter\def\csname langci@fl.mv-nemotron.16k.avg.q\endcsname{\ensuremath{q < 0.001}}
\expandafter\def\csname langci@fl.mv-fineweb.16k.arc-c\endcsname{\ensuremath{-8.5}}
\expandafter\def\csname langci@fl.mv-fineweb.16k.arc-c.lo\endcsname{\ensuremath{-11.1}}
\expandafter\def\csname langci@fl.mv-fineweb.16k.arc-c.hi\endcsname{\ensuremath{-6.0}}
\expandafter\def\csname langci@fl.mv-fineweb.16k.arc-c.q\endcsname{\ensuremath{q < 0.001}}
\expandafter\def\csname langci@fl.mv-fineweb.16k.arc-e\endcsname{\ensuremath{-8.2}}
\expandafter\def\csname langci@fl.mv-fineweb.16k.arc-e.lo\endcsname{\ensuremath{-9.8}}
\expandafter\def\csname langci@fl.mv-fineweb.16k.arc-e.hi\endcsname{\ensuremath{-6.6}}
\expandafter\def\csname langci@fl.mv-fineweb.16k.arc-e.q\endcsname{\ensuremath{q < 0.001}}
\expandafter\def\csname langci@fl.mv-fineweb.16k.boolq\endcsname{\ensuremath{-5.0}}
\expandafter\def\csname langci@fl.mv-fineweb.16k.boolq.lo\endcsname{\ensuremath{-6.5}}
\expandafter\def\csname langci@fl.mv-fineweb.16k.boolq.hi\endcsname{\ensuremath{-3.5}}
\expandafter\def\csname langci@fl.mv-fineweb.16k.boolq.q\endcsname{\ensuremath{q < 0.001}}
\expandafter\def\csname langci@fl.mv-fineweb.16k.csqa\endcsname{\ensuremath{-7.6}}
\expandafter\def\csname langci@fl.mv-fineweb.16k.csqa.lo\endcsname{\ensuremath{-10.6}}
\expandafter\def\csname langci@fl.mv-fineweb.16k.csqa.hi\endcsname{\ensuremath{-4.6}}
\expandafter\def\csname langci@fl.mv-fineweb.16k.csqa.q\endcsname{\ensuremath{q < 0.001}}
\expandafter\def\csname langci@fl.mv-fineweb.16k.copa\endcsname{\ensuremath{-12.0}}
\expandafter\def\csname langci@fl.mv-fineweb.16k.copa.lo\endcsname{\ensuremath{-19.0}}
\expandafter\def\csname langci@fl.mv-fineweb.16k.copa.hi\endcsname{\ensuremath{-5.0}}
\expandafter\def\csname langci@fl.mv-fineweb.16k.copa.q\endcsname{\ensuremath{q < 0.001}}
\expandafter\def\csname langci@fl.mv-fineweb.16k.hellas\endcsname{\ensuremath{-9.4}}
\expandafter\def\csname langci@fl.mv-fineweb.16k.hellas.lo\endcsname{\ensuremath{-10.0}}
\expandafter\def\csname langci@fl.mv-fineweb.16k.hellas.hi\endcsname{\ensuremath{-8.7}}
\expandafter\def\csname langci@fl.mv-fineweb.16k.hellas.q\endcsname{\ensuremath{q < 0.001}}
\expandafter\def\csname langci@fl.mv-fineweb.16k.lambada\endcsname{\ensuremath{-6.7}}
\expandafter\def\csname langci@fl.mv-fineweb.16k.lambada.lo\endcsname{\ensuremath{-7.9}}
\expandafter\def\csname langci@fl.mv-fineweb.16k.lambada.hi\endcsname{\ensuremath{-5.5}}
\expandafter\def\csname langci@fl.mv-fineweb.16k.lambada.q\endcsname{\ensuremath{q < 0.001}}
\expandafter\def\csname langci@fl.mv-fineweb.16k.mmlu\endcsname{\ensuremath{-5.3}}
\expandafter\def\csname langci@fl.mv-fineweb.16k.mmlu.lo\endcsname{\ensuremath{-6.2}}
\expandafter\def\csname langci@fl.mv-fineweb.16k.mmlu.hi\endcsname{\ensuremath{-4.4}}
\expandafter\def\csname langci@fl.mv-fineweb.16k.mmlu.q\endcsname{\ensuremath{q < 0.001}}
\expandafter\def\csname langci@fl.mv-fineweb.16k.obqa\endcsname{\ensuremath{-10.0}}
\expandafter\def\csname langci@fl.mv-fineweb.16k.obqa.lo\endcsname{\ensuremath{-13.6}}
\expandafter\def\csname langci@fl.mv-fineweb.16k.obqa.hi\endcsname{\ensuremath{-6.2}}
\expandafter\def\csname langci@fl.mv-fineweb.16k.obqa.q\endcsname{\ensuremath{q < 0.001}}
\expandafter\def\csname langci@fl.mv-fineweb.16k.piqa\endcsname{\ensuremath{-6.9}}
\expandafter\def\csname langci@fl.mv-fineweb.16k.piqa.lo\endcsname{\ensuremath{-8.7}}
\expandafter\def\csname langci@fl.mv-fineweb.16k.piqa.hi\endcsname{\ensuremath{-5.2}}
\expandafter\def\csname langci@fl.mv-fineweb.16k.piqa.q\endcsname{\ensuremath{q < 0.001}}
\expandafter\def\csname langci@fl.mv-fineweb.16k.winog\endcsname{\ensuremath{-4.2}}
\expandafter\def\csname langci@fl.mv-fineweb.16k.winog.lo\endcsname{\ensuremath{-7.0}}
\expandafter\def\csname langci@fl.mv-fineweb.16k.winog.hi\endcsname{\ensuremath{-1.0}}
\expandafter\def\csname langci@fl.mv-fineweb.16k.winog.q\endcsname{\ensuremath{q = 0.014}}
\expandafter\def\csname langci@fl.mv-fineweb.16k.avg\endcsname{\ensuremath{-7.62}}
\expandafter\def\csname langci@fl.mv-fineweb.16k.avg.lo\endcsname{\ensuremath{-8.53}}
\expandafter\def\csname langci@fl.mv-fineweb.16k.avg.hi\endcsname{\ensuremath{-6.73}}
\expandafter\def\csname langci@fl.mv-fineweb.16k.avg.q\endcsname{\ensuremath{q < 0.001}}
\expandafter\def\csname langci@fl.comma-nemotron.16k.arc-c\endcsname{\ensuremath{-10.4}}
\expandafter\def\csname langci@fl.comma-nemotron.16k.arc-c.lo\endcsname{\ensuremath{-12.8}}
\expandafter\def\csname langci@fl.comma-nemotron.16k.arc-c.hi\endcsname{\ensuremath{-7.9}}
\expandafter\def\csname langci@fl.comma-nemotron.16k.arc-c.q\endcsname{\ensuremath{q < 0.001}}
\expandafter\def\csname langci@fl.comma-nemotron.16k.arc-e\endcsname{\ensuremath{-9.5}}
\expandafter\def\csname langci@fl.comma-nemotron.16k.arc-e.lo\endcsname{\ensuremath{-11.1}}
\expandafter\def\csname langci@fl.comma-nemotron.16k.arc-e.hi\endcsname{\ensuremath{-7.9}}
\expandafter\def\csname langci@fl.comma-nemotron.16k.arc-e.q\endcsname{\ensuremath{q < 0.001}}
\expandafter\def\csname langci@fl.comma-nemotron.16k.boolq\endcsname{\ensuremath{-1.2}}
\expandafter\def\csname langci@fl.comma-nemotron.16k.boolq.lo\endcsname{\ensuremath{-2.6}}
\expandafter\def\csname langci@fl.comma-nemotron.16k.boolq.hi\endcsname{\ensuremath{+0.2}}
\expandafter\def\csname langci@fl.comma-nemotron.16k.boolq.q\endcsname{\ensuremath{q = 0.105}}
\expandafter\def\csname langci@fl.comma-nemotron.16k.csqa\endcsname{\ensuremath{-12.7}}
\expandafter\def\csname langci@fl.comma-nemotron.16k.csqa.lo\endcsname{\ensuremath{-15.6}}
\expandafter\def\csname langci@fl.comma-nemotron.16k.csqa.hi\endcsname{\ensuremath{-9.7}}
\expandafter\def\csname langci@fl.comma-nemotron.16k.csqa.q\endcsname{\ensuremath{q < 0.001}}
\expandafter\def\csname langci@fl.comma-nemotron.16k.copa\endcsname{\ensuremath{-8.0}}
\expandafter\def\csname langci@fl.comma-nemotron.16k.copa.lo\endcsname{\ensuremath{-16.0}}
\expandafter\def\csname langci@fl.comma-nemotron.16k.copa.hi\endcsname{\ensuremath{+0.0}}
\expandafter\def\csname langci@fl.comma-nemotron.16k.copa.q\endcsname{\ensuremath{q = 0.069}}
\expandafter\def\csname langci@fl.comma-nemotron.16k.hellas\endcsname{\ensuremath{-14.0}}
\expandafter\def\csname langci@fl.comma-nemotron.16k.hellas.lo\endcsname{\ensuremath{-14.8}}
\expandafter\def\csname langci@fl.comma-nemotron.16k.hellas.hi\endcsname{\ensuremath{-13.1}}
\expandafter\def\csname langci@fl.comma-nemotron.16k.hellas.q\endcsname{\ensuremath{q < 0.001}}
\expandafter\def\csname langci@fl.comma-nemotron.16k.lambada\endcsname{\ensuremath{-4.9}}
\expandafter\def\csname langci@fl.comma-nemotron.16k.lambada.lo\endcsname{\ensuremath{-6.1}}
\expandafter\def\csname langci@fl.comma-nemotron.16k.lambada.hi\endcsname{\ensuremath{-3.6}}
\expandafter\def\csname langci@fl.comma-nemotron.16k.lambada.q\endcsname{\ensuremath{q < 0.001}}
\expandafter\def\csname langci@fl.comma-nemotron.16k.mmlu\endcsname{\ensuremath{-9.1}}
\expandafter\def\csname langci@fl.comma-nemotron.16k.mmlu.lo\endcsname{\ensuremath{-10.0}}
\expandafter\def\csname langci@fl.comma-nemotron.16k.mmlu.hi\endcsname{\ensuremath{-8.2}}
\expandafter\def\csname langci@fl.comma-nemotron.16k.mmlu.q\endcsname{\ensuremath{q < 0.001}}
\expandafter\def\csname langci@fl.comma-nemotron.16k.obqa\endcsname{\ensuremath{-2.6}}
\expandafter\def\csname langci@fl.comma-nemotron.16k.obqa.lo\endcsname{\ensuremath{-5.8}}
\expandafter\def\csname langci@fl.comma-nemotron.16k.obqa.hi\endcsname{\ensuremath{+0.8}}
\expandafter\def\csname langci@fl.comma-nemotron.16k.obqa.q\endcsname{\ensuremath{q = 0.146}}
\expandafter\def\csname langci@fl.comma-nemotron.16k.piqa\endcsname{\ensuremath{-7.2}}
\expandafter\def\csname langci@fl.comma-nemotron.16k.piqa.lo\endcsname{\ensuremath{-8.9}}
\expandafter\def\csname langci@fl.comma-nemotron.16k.piqa.hi\endcsname{\ensuremath{-5.4}}
\expandafter\def\csname langci@fl.comma-nemotron.16k.piqa.q\endcsname{\ensuremath{q < 0.001}}
\expandafter\def\csname langci@fl.comma-nemotron.16k.winog\endcsname{\ensuremath{-3.5}}
\expandafter\def\csname langci@fl.comma-nemotron.16k.winog.lo\endcsname{\ensuremath{-6.5}}
\expandafter\def\csname langci@fl.comma-nemotron.16k.winog.hi\endcsname{\ensuremath{-0.6}}
\expandafter\def\csname langci@fl.comma-nemotron.16k.winog.q\endcsname{\ensuremath{q = 0.016}}
\expandafter\def\csname langci@fl.comma-nemotron.16k.avg\endcsname{\ensuremath{-7.55}}
\expandafter\def\csname langci@fl.comma-nemotron.16k.avg.lo\endcsname{\ensuremath{-8.50}}
\expandafter\def\csname langci@fl.comma-nemotron.16k.avg.hi\endcsname{\ensuremath{-6.63}}
\expandafter\def\csname langci@fl.comma-nemotron.16k.avg.q\endcsname{\ensuremath{q < 0.001}}
\expandafter\def\csname langci@fl.comma-fineweb.16k.arc-c\endcsname{\ensuremath{-8.3}}
\expandafter\def\csname langci@fl.comma-fineweb.16k.arc-c.lo\endcsname{\ensuremath{-10.6}}
\expandafter\def\csname langci@fl.comma-fineweb.16k.arc-c.hi\endcsname{\ensuremath{-6.0}}
\expandafter\def\csname langci@fl.comma-fineweb.16k.arc-c.q\endcsname{\ensuremath{q < 0.001}}
\expandafter\def\csname langci@fl.comma-fineweb.16k.arc-e\endcsname{\ensuremath{-7.7}}
\expandafter\def\csname langci@fl.comma-fineweb.16k.arc-e.lo\endcsname{\ensuremath{-9.3}}
\expandafter\def\csname langci@fl.comma-fineweb.16k.arc-e.hi\endcsname{\ensuremath{-6.1}}
\expandafter\def\csname langci@fl.comma-fineweb.16k.arc-e.q\endcsname{\ensuremath{q < 0.001}}
\expandafter\def\csname langci@fl.comma-fineweb.16k.boolq\endcsname{\ensuremath{+0.7}}
\expandafter\def\csname langci@fl.comma-fineweb.16k.boolq.lo\endcsname{\ensuremath{-0.7}}
\expandafter\def\csname langci@fl.comma-fineweb.16k.boolq.hi\endcsname{\ensuremath{+2.2}}
\expandafter\def\csname langci@fl.comma-fineweb.16k.boolq.q\endcsname{\ensuremath{q = 0.312}}
\expandafter\def\csname langci@fl.comma-fineweb.16k.csqa\endcsname{\ensuremath{-7.5}}
\expandafter\def\csname langci@fl.comma-fineweb.16k.csqa.lo\endcsname{\ensuremath{-10.5}}
\expandafter\def\csname langci@fl.comma-fineweb.16k.csqa.hi\endcsname{\ensuremath{-4.5}}
\expandafter\def\csname langci@fl.comma-fineweb.16k.csqa.q\endcsname{\ensuremath{q < 0.001}}
\expandafter\def\csname langci@fl.comma-fineweb.16k.copa\endcsname{\ensuremath{-6.0}}
\expandafter\def\csname langci@fl.comma-fineweb.16k.copa.lo\endcsname{\ensuremath{-13.0}}
\expandafter\def\csname langci@fl.comma-fineweb.16k.copa.hi\endcsname{\ensuremath{+1.0}}
\expandafter\def\csname langci@fl.comma-fineweb.16k.copa.q\endcsname{\ensuremath{q = 0.127}}
\expandafter\def\csname langci@fl.comma-fineweb.16k.hellas\endcsname{\ensuremath{-8.8}}
\expandafter\def\csname langci@fl.comma-fineweb.16k.hellas.lo\endcsname{\ensuremath{-9.5}}
\expandafter\def\csname langci@fl.comma-fineweb.16k.hellas.hi\endcsname{\ensuremath{-8.1}}
\expandafter\def\csname langci@fl.comma-fineweb.16k.hellas.q\endcsname{\ensuremath{q < 0.001}}
\expandafter\def\csname langci@fl.comma-fineweb.16k.lambada\endcsname{\ensuremath{-2.4}}
\expandafter\def\csname langci@fl.comma-fineweb.16k.lambada.lo\endcsname{\ensuremath{-3.7}}
\expandafter\def\csname langci@fl.comma-fineweb.16k.lambada.hi\endcsname{\ensuremath{-1.2}}
\expandafter\def\csname langci@fl.comma-fineweb.16k.lambada.q\endcsname{\ensuremath{q < 0.001}}
\expandafter\def\csname langci@fl.comma-fineweb.16k.mmlu\endcsname{\ensuremath{-6.0}}
\expandafter\def\csname langci@fl.comma-fineweb.16k.mmlu.lo\endcsname{\ensuremath{-6.9}}
\expandafter\def\csname langci@fl.comma-fineweb.16k.mmlu.hi\endcsname{\ensuremath{-5.0}}
\expandafter\def\csname langci@fl.comma-fineweb.16k.mmlu.q\endcsname{\ensuremath{q < 0.001}}
\expandafter\def\csname langci@fl.comma-fineweb.16k.obqa\endcsname{\ensuremath{-6.2}}
\expandafter\def\csname langci@fl.comma-fineweb.16k.obqa.lo\endcsname{\ensuremath{-9.6}}
\expandafter\def\csname langci@fl.comma-fineweb.16k.obqa.hi\endcsname{\ensuremath{-3.0}}
\expandafter\def\csname langci@fl.comma-fineweb.16k.obqa.q\endcsname{\ensuremath{q < 0.001}}
\expandafter\def\csname langci@fl.comma-fineweb.16k.piqa\endcsname{\ensuremath{-6.0}}
\expandafter\def\csname langci@fl.comma-fineweb.16k.piqa.lo\endcsname{\ensuremath{-7.7}}
\expandafter\def\csname langci@fl.comma-fineweb.16k.piqa.hi\endcsname{\ensuremath{-4.4}}
\expandafter\def\csname langci@fl.comma-fineweb.16k.piqa.q\endcsname{\ensuremath{q < 0.001}}
\expandafter\def\csname langci@fl.comma-fineweb.16k.winog\endcsname{\ensuremath{-2.8}}
\expandafter\def\csname langci@fl.comma-fineweb.16k.winog.lo\endcsname{\ensuremath{-5.7}}
\expandafter\def\csname langci@fl.comma-fineweb.16k.winog.hi\endcsname{\ensuremath{-0.1}}
\expandafter\def\csname langci@fl.comma-fineweb.16k.winog.q\endcsname{\ensuremath{q = 0.054}}
\expandafter\def\csname langci@fl.comma-fineweb.16k.avg\endcsname{\ensuremath{-5.54}}
\expandafter\def\csname langci@fl.comma-fineweb.16k.avg.lo\endcsname{\ensuremath{-6.42}}
\expandafter\def\csname langci@fl.comma-fineweb.16k.avg.hi\endcsname{\ensuremath{-4.67}}
\expandafter\def\csname langci@fl.comma-fineweb.16k.avg.q\endcsname{\ensuremath{q < 0.001}}
\expandafter\def\csname langci@fl.mv-nonperm.16k.arc-c\endcsname{\ensuremath{+1.6}}
\expandafter\def\csname langci@fl.mv-nonperm.16k.arc-c.lo\endcsname{\ensuremath{-1.3}}
\expandafter\def\csname langci@fl.mv-nonperm.16k.arc-c.hi\endcsname{\ensuremath{+4.4}}
\expandafter\def\csname langci@fl.mv-nonperm.16k.arc-c.q\endcsname{\ensuremath{q = 0.462}}
\expandafter\def\csname langci@fl.mv-nonperm.16k.arc-e\endcsname{\ensuremath{+2.1}}
\expandafter\def\csname langci@fl.mv-nonperm.16k.arc-e.lo\endcsname{\ensuremath{+0.3}}
\expandafter\def\csname langci@fl.mv-nonperm.16k.arc-e.hi\endcsname{\ensuremath{+3.9}}
\expandafter\def\csname langci@fl.mv-nonperm.16k.arc-e.q\endcsname{\ensuremath{q = 0.061}}
\expandafter\def\csname langci@fl.mv-nonperm.16k.boolq\endcsname{\ensuremath{+5.7}}
\expandafter\def\csname langci@fl.mv-nonperm.16k.boolq.lo\endcsname{\ensuremath{+3.5}}
\expandafter\def\csname langci@fl.mv-nonperm.16k.boolq.hi\endcsname{\ensuremath{+7.8}}
\expandafter\def\csname langci@fl.mv-nonperm.16k.boolq.q\endcsname{\ensuremath{q = 0.002}}
\expandafter\def\csname langci@fl.mv-nonperm.16k.csqa\endcsname{\ensuremath{+3.0}}
\expandafter\def\csname langci@fl.mv-nonperm.16k.csqa.lo\endcsname{\ensuremath{-1.1}}
\expandafter\def\csname langci@fl.mv-nonperm.16k.csqa.hi\endcsname{\ensuremath{+7.1}}
\expandafter\def\csname langci@fl.mv-nonperm.16k.csqa.q\endcsname{\ensuremath{q = 0.305}}
\expandafter\def\csname langci@fl.mv-nonperm.16k.copa\endcsname{\ensuremath{-7.0}}
\expandafter\def\csname langci@fl.mv-nonperm.16k.copa.lo\endcsname{\ensuremath{-16.0}}
\expandafter\def\csname langci@fl.mv-nonperm.16k.copa.hi\endcsname{\ensuremath{+1.0}}
\expandafter\def\csname langci@fl.mv-nonperm.16k.copa.q\endcsname{\ensuremath{q = 0.229}}
\expandafter\def\csname langci@fl.mv-nonperm.16k.hellas\endcsname{\ensuremath{+4.4}}
\expandafter\def\csname langci@fl.mv-nonperm.16k.hellas.lo\endcsname{\ensuremath{+3.6}}
\expandafter\def\csname langci@fl.mv-nonperm.16k.hellas.hi\endcsname{\ensuremath{+5.1}}
\expandafter\def\csname langci@fl.mv-nonperm.16k.hellas.q\endcsname{\ensuremath{q = 0.002}}
\expandafter\def\csname langci@fl.mv-nonperm.16k.lambada\endcsname{\ensuremath{-0.9}}
\expandafter\def\csname langci@fl.mv-nonperm.16k.lambada.lo\endcsname{\ensuremath{-2.3}}
\expandafter\def\csname langci@fl.mv-nonperm.16k.lambada.hi\endcsname{\ensuremath{+0.5}}
\expandafter\def\csname langci@fl.mv-nonperm.16k.lambada.q\endcsname{\ensuremath{q = 0.355}}
\expandafter\def\csname langci@fl.mv-nonperm.16k.mmlu\endcsname{\ensuremath{+3.7}}
\expandafter\def\csname langci@fl.mv-nonperm.16k.mmlu.lo\endcsname{\ensuremath{+2.7}}
\expandafter\def\csname langci@fl.mv-nonperm.16k.mmlu.hi\endcsname{\ensuremath{+4.9}}
\expandafter\def\csname langci@fl.mv-nonperm.16k.mmlu.q\endcsname{\ensuremath{q = 0.002}}
\expandafter\def\csname langci@fl.mv-nonperm.16k.obqa\endcsname{\ensuremath{-0.5}}
\expandafter\def\csname langci@fl.mv-nonperm.16k.obqa.lo\endcsname{\ensuremath{-4.2}}
\expandafter\def\csname langci@fl.mv-nonperm.16k.obqa.hi\endcsname{\ensuremath{+3.5}}
\expandafter\def\csname langci@fl.mv-nonperm.16k.obqa.q\endcsname{\ensuremath{q = 0.905}}
\expandafter\def\csname langci@fl.mv-nonperm.16k.piqa\endcsname{\ensuremath{+0.0}}
\expandafter\def\csname langci@fl.mv-nonperm.16k.piqa.lo\endcsname{\ensuremath{-1.8}}
\expandafter\def\csname langci@fl.mv-nonperm.16k.piqa.hi\endcsname{\ensuremath{+1.7}}
\expandafter\def\csname langci@fl.mv-nonperm.16k.piqa.q\endcsname{\ensuremath{q = 0.999}}
\expandafter\def\csname langci@fl.mv-nonperm.16k.winog\endcsname{\ensuremath{+1.4}}
\expandafter\def\csname langci@fl.mv-nonperm.16k.winog.lo\endcsname{\ensuremath{-2.1}}
\expandafter\def\csname langci@fl.mv-nonperm.16k.winog.hi\endcsname{\ensuremath{+5.0}}
\expandafter\def\csname langci@fl.mv-nonperm.16k.winog.q\endcsname{\ensuremath{q = 0.555}}
\expandafter\def\csname langci@fl.mv-nonperm.16k.avg\endcsname{\ensuremath{+1.22}}
\expandafter\def\csname langci@fl.mv-nonperm.16k.avg.lo\endcsname{\ensuremath{+0.15}}
\expandafter\def\csname langci@fl.mv-nonperm.16k.avg.hi\endcsname{\ensuremath{+2.33}}
\expandafter\def\csname langci@fl.mv-nonperm.16k.avg.q\endcsname{\ensuremath{q = 0.028}}
\expandafter\def\csname langci@fl.comma-nonperm.16k.arc-c\endcsname{\ensuremath{+1.1}}
\expandafter\def\csname langci@fl.comma-nonperm.16k.arc-c.lo\endcsname{\ensuremath{-1.6}}
\expandafter\def\csname langci@fl.comma-nonperm.16k.arc-c.hi\endcsname{\ensuremath{+3.8}}
\expandafter\def\csname langci@fl.comma-nonperm.16k.arc-c.q\endcsname{\ensuremath{q = 0.589}}
\expandafter\def\csname langci@fl.comma-nonperm.16k.arc-e\endcsname{\ensuremath{+3.0}}
\expandafter\def\csname langci@fl.comma-nonperm.16k.arc-e.lo\endcsname{\ensuremath{+1.2}}
\expandafter\def\csname langci@fl.comma-nonperm.16k.arc-e.hi\endcsname{\ensuremath{+4.9}}
\expandafter\def\csname langci@fl.comma-nonperm.16k.arc-e.q\endcsname{\ensuremath{q = 0.008}}
\expandafter\def\csname langci@fl.comma-nonperm.16k.boolq\endcsname{\ensuremath{+9.3}}
\expandafter\def\csname langci@fl.comma-nonperm.16k.boolq.lo\endcsname{\ensuremath{+7.1}}
\expandafter\def\csname langci@fl.comma-nonperm.16k.boolq.hi\endcsname{\ensuremath{+11.7}}
\expandafter\def\csname langci@fl.comma-nonperm.16k.boolq.q\endcsname{\ensuremath{q = 0.002}}
\expandafter\def\csname langci@fl.comma-nonperm.16k.csqa\endcsname{\ensuremath{+2.9}}
\expandafter\def\csname langci@fl.comma-nonperm.16k.csqa.lo\endcsname{\ensuremath{-0.7}}
\expandafter\def\csname langci@fl.comma-nonperm.16k.csqa.hi\endcsname{\ensuremath{+6.7}}
\expandafter\def\csname langci@fl.comma-nonperm.16k.csqa.q\endcsname{\ensuremath{q = 0.229}}
\expandafter\def\csname langci@fl.comma-nonperm.16k.copa\endcsname{\ensuremath{-1.0}}
\expandafter\def\csname langci@fl.comma-nonperm.16k.copa.lo\endcsname{\ensuremath{-9.0}}
\expandafter\def\csname langci@fl.comma-nonperm.16k.copa.hi\endcsname{\ensuremath{+7.0}}
\expandafter\def\csname langci@fl.comma-nonperm.16k.copa.q\endcsname{\ensuremath{q = 0.920}}
\expandafter\def\csname langci@fl.comma-nonperm.16k.hellas\endcsname{\ensuremath{+3.5}}
\expandafter\def\csname langci@fl.comma-nonperm.16k.hellas.lo\endcsname{\ensuremath{+2.7}}
\expandafter\def\csname langci@fl.comma-nonperm.16k.hellas.hi\endcsname{\ensuremath{+4.2}}
\expandafter\def\csname langci@fl.comma-nonperm.16k.hellas.q\endcsname{\ensuremath{q = 0.002}}
\expandafter\def\csname langci@fl.comma-nonperm.16k.lambada\endcsname{\ensuremath{-2.0}}
\expandafter\def\csname langci@fl.comma-nonperm.16k.lambada.lo\endcsname{\ensuremath{-3.4}}
\expandafter\def\csname langci@fl.comma-nonperm.16k.lambada.hi\endcsname{\ensuremath{-0.5}}
\expandafter\def\csname langci@fl.comma-nonperm.16k.lambada.q\endcsname{\ensuremath{q = 0.021}}
\expandafter\def\csname langci@fl.comma-nonperm.16k.mmlu\endcsname{\ensuremath{+2.4}}
\expandafter\def\csname langci@fl.comma-nonperm.16k.mmlu.lo\endcsname{\ensuremath{+1.2}}
\expandafter\def\csname langci@fl.comma-nonperm.16k.mmlu.hi\endcsname{\ensuremath{+3.5}}
\expandafter\def\csname langci@fl.comma-nonperm.16k.mmlu.q\endcsname{\ensuremath{q = 0.002}}
\expandafter\def\csname langci@fl.comma-nonperm.16k.obqa\endcsname{\ensuremath{+4.5}}
\expandafter\def\csname langci@fl.comma-nonperm.16k.obqa.lo\endcsname{\ensuremath{+1.1}}
\expandafter\def\csname langci@fl.comma-nonperm.16k.obqa.hi\endcsname{\ensuremath{+7.9}}
\expandafter\def\csname langci@fl.comma-nonperm.16k.obqa.q\endcsname{\ensuremath{q = 0.048}}
\expandafter\def\csname langci@fl.comma-nonperm.16k.piqa\endcsname{\ensuremath{-1.1}}
\expandafter\def\csname langci@fl.comma-nonperm.16k.piqa.lo\endcsname{\ensuremath{-2.9}}
\expandafter\def\csname langci@fl.comma-nonperm.16k.piqa.hi\endcsname{\ensuremath{+0.9}}
\expandafter\def\csname langci@fl.comma-nonperm.16k.piqa.q\endcsname{\ensuremath{q = 0.436}}
\expandafter\def\csname langci@fl.comma-nonperm.16k.winog\endcsname{\ensuremath{-0.1}}
\expandafter\def\csname langci@fl.comma-nonperm.16k.winog.lo\endcsname{\ensuremath{-3.6}}
\expandafter\def\csname langci@fl.comma-nonperm.16k.winog.hi\endcsname{\ensuremath{+3.2}}
\expandafter\def\csname langci@fl.comma-nonperm.16k.winog.q\endcsname{\ensuremath{q = 0.967}}
\expandafter\def\csname langci@fl.comma-nonperm.16k.avg\endcsname{\ensuremath{+2.04}}
\expandafter\def\csname langci@fl.comma-nonperm.16k.avg.lo\endcsname{\ensuremath{+1.06}}
\expandafter\def\csname langci@fl.comma-nonperm.16k.avg.hi\endcsname{\ensuremath{+3.09}}
\expandafter\def\csname langci@fl.comma-nonperm.16k.avg.q\endcsname{\ensuremath{q = 0.001}}
\expandafter\def\csname langci@fl.front-loading.4k.min\endcsname{\ensuremath{+0.38}}
\expandafter\def\csname langci@fl.front-loading.4k.max\endcsname{\ensuremath{+6.57}}
\expandafter\def\csname langci@fl.front-loading.4k.qmax\endcsname{\ensuremath{q \le 0.377}}
\expandafter\def\csname langci@fl.front-loading.16k.min\endcsname{\ensuremath{+0.51}}
\expandafter\def\csname langci@fl.front-loading.16k.max\endcsname{\ensuremath{+5.27}}
\expandafter\def\csname langci@fl.front-loading.16k.qmax\endcsname{\ensuremath{q \le 0.258}}
\expandafter\def\csname langci@fl.interaction.4k.min\endcsname{\ensuremath{+1.53}}
\expandafter\def\csname langci@fl.interaction.4k.max\endcsname{\ensuremath{+3.33}}
\expandafter\def\csname langci@fl.interaction.4k.qmax\endcsname{\ensuremath{q \le 0.010}}
\expandafter\def\csname langci@fl.interaction.16k.min\endcsname{\ensuremath{+1.22}}
\expandafter\def\csname langci@fl.interaction.16k.max\endcsname{\ensuremath{+2.04}}
\expandafter\def\csname langci@fl.interaction.16k.qmax\endcsname{\ensuremath{q \le 0.028}}
\expandafter\def\csname langci@fl.permissiveness.4k.min\endcsname{\ensuremath{-8.73}}
\expandafter\def\csname langci@fl.permissiveness.4k.max\endcsname{\ensuremath{-6.23}}
\expandafter\def\csname langci@fl.permissiveness.4k.qmax\endcsname{\ensuremath{q < 0.001}}
\expandafter\def\csname langci@fl.permissiveness.16k.min\endcsname{\ensuremath{-9.62}}
\expandafter\def\csname langci@fl.permissiveness.16k.max\endcsname{\ensuremath{-5.54}}
\expandafter\def\csname langci@fl.permissiveness.16k.qmax\endcsname{\ensuremath{q < 0.001}}

\providecommand{\pzoo}[1]{\ifcsname pzoo@#1\endcsname\csname pzoo@#1\endcsname\else\textbf{??#1??}\fi}
\expandafter\def\csname pzoo@comma.4k.base.a24\endcsname{0.0}
\expandafter\def\csname pzoo@comma.4k.base.a24.sd\endcsname{0.00}
\expandafter\def\csname pzoo@comma.4k.base.a25\endcsname{0.0}
\expandafter\def\csname pzoo@comma.4k.base.a25.sd\endcsname{0.00}
\expandafter\def\csname pzoo@comma.4k.base.amc\endcsname{0.0}
\expandafter\def\csname pzoo@comma.4k.base.amc.sd\endcsname{0.00}
\expandafter\def\csname pzoo@comma.4k.base.gpqa\endcsname{20.2}
\expandafter\def\csname pzoo@comma.4k.base.gpqa.sd\endcsname{1.34}
\expandafter\def\csname pzoo@comma.4k.base.he\endcsname{7.9}
\expandafter\def\csname pzoo@comma.4k.base.he.sd\endcsname{0.00}
\expandafter\def\csname pzoo@comma.4k.base.ife\endcsname{38.4}
\expandafter\def\csname pzoo@comma.4k.base.ife.sd\endcsname{0.00}
\expandafter\def\csname pzoo@comma.4k.base.jee\endcsname{0.0}
\expandafter\def\csname pzoo@comma.4k.base.jee.sd\endcsname{0.00}
\expandafter\def\csname pzoo@comma.4k.base.lcb\endcsname{0.0}
\expandafter\def\csname pzoo@comma.4k.base.lcb.sd\endcsname{0.00}
\expandafter\def\csname pzoo@comma.4k.base.m500\endcsname{0.0}
\expandafter\def\csname pzoo@comma.4k.base.m500.sd\endcsname{0.00}
\expandafter\def\csname pzoo@comma.4k.base.mbpp\endcsname{8.8}
\expandafter\def\csname pzoo@comma.4k.base.mbpp.sd\endcsname{0.20}
\expandafter\def\csname pzoo@comma.4k.base.avg\endcsname{7.3}
\expandafter\def\csname pzoo@comma.4k.base.avg.sd\endcsname{0.12}
\expandafter\def\csname pzoo@comma.4k.base.gsm8k\endcsname{5.5}
\expandafter\def\csname pzoo@comma.4k.base.gsm8k.sd\endcsname{0.00}
\expandafter\def\csname pzoo@comma.4k.dpo.a24\endcsname{0.0}
\expandafter\def\csname pzoo@comma.4k.dpo.a24.sd\endcsname{0.00}
\expandafter\def\csname pzoo@comma.4k.dpo.a25\endcsname{0.0}
\expandafter\def\csname pzoo@comma.4k.dpo.a25.sd\endcsname{0.00}
\expandafter\def\csname pzoo@comma.4k.dpo.amc\endcsname{0.0}
\expandafter\def\csname pzoo@comma.4k.dpo.amc.sd\endcsname{0.00}
\expandafter\def\csname pzoo@comma.4k.dpo.gpqa\endcsname{26.8}
\expandafter\def\csname pzoo@comma.4k.dpo.gpqa.sd\endcsname{1.34}
\expandafter\def\csname pzoo@comma.4k.dpo.he\endcsname{15.2}
\expandafter\def\csname pzoo@comma.4k.dpo.he.sd\endcsname{0.00}
\expandafter\def\csname pzoo@comma.4k.dpo.ife\endcsname{44.7}
\expandafter\def\csname pzoo@comma.4k.dpo.ife.sd\endcsname{0.53}
\expandafter\def\csname pzoo@comma.4k.dpo.jee\endcsname{3.9}
\expandafter\def\csname pzoo@comma.4k.dpo.jee.sd\endcsname{0.49}
\expandafter\def\csname pzoo@comma.4k.dpo.lcb\endcsname{0.6}
\expandafter\def\csname pzoo@comma.4k.dpo.lcb.sd\endcsname{0.16}
\expandafter\def\csname pzoo@comma.4k.dpo.m500\endcsname{2.5}
\expandafter\def\csname pzoo@comma.4k.dpo.m500.sd\endcsname{0.31}
\expandafter\def\csname pzoo@comma.4k.dpo.mbpp\endcsname{22.7}
\expandafter\def\csname pzoo@comma.4k.dpo.mbpp.sd\endcsname{0.12}
\expandafter\def\csname pzoo@comma.4k.dpo.avg\endcsname{11.5}
\expandafter\def\csname pzoo@comma.4k.dpo.avg.sd\endcsname{0.07}
\expandafter\def\csname pzoo@comma.4k.dpo.gsm8k\endcsname{9.7}
\expandafter\def\csname pzoo@comma.4k.dpo.gsm8k.sd\endcsname{0.00}
\expandafter\def\csname pzoo@comma.4k.sft.a24\endcsname{0.0}
\expandafter\def\csname pzoo@comma.4k.sft.a24.sd\endcsname{0.00}
\expandafter\def\csname pzoo@comma.4k.sft.a25\endcsname{0.0}
\expandafter\def\csname pzoo@comma.4k.sft.a25.sd\endcsname{0.00}
\expandafter\def\csname pzoo@comma.4k.sft.amc\endcsname{0.0}
\expandafter\def\csname pzoo@comma.4k.sft.amc.sd\endcsname{0.00}
\expandafter\def\csname pzoo@comma.4k.sft.gpqa\endcsname{25.6}
\expandafter\def\csname pzoo@comma.4k.sft.gpqa.sd\endcsname{0.29}
\expandafter\def\csname pzoo@comma.4k.sft.he\endcsname{15.2}
\expandafter\def\csname pzoo@comma.4k.sft.he.sd\endcsname{0.00}
\expandafter\def\csname pzoo@comma.4k.sft.ife\endcsname{42.4}
\expandafter\def\csname pzoo@comma.4k.sft.ife.sd\endcsname{0.08}
\expandafter\def\csname pzoo@comma.4k.sft.jee\endcsname{3.9}
\expandafter\def\csname pzoo@comma.4k.sft.jee.sd\endcsname{0.25}
\expandafter\def\csname pzoo@comma.4k.sft.lcb\endcsname{0.2}
\expandafter\def\csname pzoo@comma.4k.sft.lcb.sd\endcsname{0.16}
\expandafter\def\csname pzoo@comma.4k.sft.m500\endcsname{2.5}
\expandafter\def\csname pzoo@comma.4k.sft.m500.sd\endcsname{0.23}
\expandafter\def\csname pzoo@comma.4k.sft.mbpp\endcsname{22.5}
\expandafter\def\csname pzoo@comma.4k.sft.mbpp.sd\endcsname{0.46}
\expandafter\def\csname pzoo@comma.4k.sft.avg\endcsname{11.1}
\expandafter\def\csname pzoo@comma.4k.sft.avg.sd\endcsname{0.08}
\expandafter\def\csname pzoo@comma.4k.sft.gsm8k\endcsname{9.3}
\expandafter\def\csname pzoo@comma.4k.sft.gsm8k.sd\endcsname{0.00}
\expandafter\def\csname pzoo@comma.16k.base.a24\endcsname{0.0}
\expandafter\def\csname pzoo@comma.16k.base.a24.sd\endcsname{0.00}
\expandafter\def\csname pzoo@comma.16k.base.a25\endcsname{0.0}
\expandafter\def\csname pzoo@comma.16k.base.a25.sd\endcsname{0.00}
\expandafter\def\csname pzoo@comma.16k.base.amc\endcsname{1.7}
\expandafter\def\csname pzoo@comma.16k.base.amc.sd\endcsname{1.44}
\expandafter\def\csname pzoo@comma.16k.base.gpqa\endcsname{25.8}
\expandafter\def\csname pzoo@comma.16k.base.gpqa.sd\endcsname{1.01}
\expandafter\def\csname pzoo@comma.16k.base.he\endcsname{13.4}
\expandafter\def\csname pzoo@comma.16k.base.he.sd\endcsname{0.00}
\expandafter\def\csname pzoo@comma.16k.base.ife\endcsname{41.9}
\expandafter\def\csname pzoo@comma.16k.base.ife.sd\endcsname{0.64}
\expandafter\def\csname pzoo@comma.16k.base.jee\endcsname{7.8}
\expandafter\def\csname pzoo@comma.16k.base.jee.sd\endcsname{0.19}
\expandafter\def\csname pzoo@comma.16k.base.lcb\endcsname{0.0}
\expandafter\def\csname pzoo@comma.16k.base.lcb.sd\endcsname{0.00}
\expandafter\def\csname pzoo@comma.16k.base.m500\endcsname{2.8}
\expandafter\def\csname pzoo@comma.16k.base.m500.sd\endcsname{0.35}
\expandafter\def\csname pzoo@comma.16k.base.mbpp\endcsname{16.0}
\expandafter\def\csname pzoo@comma.16k.base.mbpp.sd\endcsname{0.20}
\expandafter\def\csname pzoo@comma.16k.base.avg\endcsname{11.1}
\expandafter\def\csname pzoo@comma.16k.base.avg.sd\endcsname{0.22}
\expandafter\def\csname pzoo@comma.16k.base.gsm8k\endcsname{12.2}
\expandafter\def\csname pzoo@comma.16k.base.gsm8k.sd\endcsname{0.00}
\expandafter\def\csname pzoo@comma.16k.dpo.a24\endcsname{0.0}
\expandafter\def\csname pzoo@comma.16k.dpo.a24.sd\endcsname{0.00}
\expandafter\def\csname pzoo@comma.16k.dpo.a25\endcsname{0.0}
\expandafter\def\csname pzoo@comma.16k.dpo.a25.sd\endcsname{0.00}
\expandafter\def\csname pzoo@comma.16k.dpo.amc\endcsname{2.5}
\expandafter\def\csname pzoo@comma.16k.dpo.amc.sd\endcsname{0.00}
\expandafter\def\csname pzoo@comma.16k.dpo.gpqa\endcsname{23.4}
\expandafter\def\csname pzoo@comma.16k.dpo.gpqa.sd\endcsname{0.29}
\expandafter\def\csname pzoo@comma.16k.dpo.he\endcsname{17.1}
\expandafter\def\csname pzoo@comma.16k.dpo.he.sd\endcsname{0.00}
\expandafter\def\csname pzoo@comma.16k.dpo.ife\endcsname{48.8}
\expandafter\def\csname pzoo@comma.16k.dpo.ife.sd\endcsname{0.68}
\expandafter\def\csname pzoo@comma.16k.dpo.jee\endcsname{5.1}
\expandafter\def\csname pzoo@comma.16k.dpo.jee.sd\endcsname{0.12}
\expandafter\def\csname pzoo@comma.16k.dpo.lcb\endcsname{0.0}
\expandafter\def\csname pzoo@comma.16k.dpo.lcb.sd\endcsname{0.00}
\expandafter\def\csname pzoo@comma.16k.dpo.m500\endcsname{2.1}
\expandafter\def\csname pzoo@comma.16k.dpo.m500.sd\endcsname{0.12}
\expandafter\def\csname pzoo@comma.16k.dpo.mbpp\endcsname{25.9}
\expandafter\def\csname pzoo@comma.16k.dpo.mbpp.sd\endcsname{0.31}
\expandafter\def\csname pzoo@comma.16k.dpo.avg\endcsname{12.0}
\expandafter\def\csname pzoo@comma.16k.dpo.avg.sd\endcsname{0.04}
\expandafter\def\csname pzoo@comma.16k.dpo.gsm8k\endcsname{6.7}
\expandafter\def\csname pzoo@comma.16k.dpo.gsm8k.sd\endcsname{0.00}
\expandafter\def\csname pzoo@comma.16k.sft.a24\endcsname{0.0}
\expandafter\def\csname pzoo@comma.16k.sft.a24.sd\endcsname{0.00}
\expandafter\def\csname pzoo@comma.16k.sft.a25\endcsname{0.0}
\expandafter\def\csname pzoo@comma.16k.sft.a25.sd\endcsname{0.00}
\expandafter\def\csname pzoo@comma.16k.sft.amc\endcsname{2.5}
\expandafter\def\csname pzoo@comma.16k.sft.amc.sd\endcsname{0.00}
\expandafter\def\csname pzoo@comma.16k.sft.gpqa\endcsname{23.2}
\expandafter\def\csname pzoo@comma.16k.sft.gpqa.sd\endcsname{0.00}
\expandafter\def\csname pzoo@comma.16k.sft.he\endcsname{16.5}
\expandafter\def\csname pzoo@comma.16k.sft.he.sd\endcsname{0.00}
\expandafter\def\csname pzoo@comma.16k.sft.ife\endcsname{47.2}
\expandafter\def\csname pzoo@comma.16k.sft.ife.sd\endcsname{0.08}
\expandafter\def\csname pzoo@comma.16k.sft.jee\endcsname{4.8}
\expandafter\def\csname pzoo@comma.16k.sft.jee.sd\endcsname{0.66}
\expandafter\def\csname pzoo@comma.16k.sft.lcb\endcsname{0.2}
\expandafter\def\csname pzoo@comma.16k.sft.lcb.sd\endcsname{0.31}
\expandafter\def\csname pzoo@comma.16k.sft.m500\endcsname{2.5}
\expandafter\def\csname pzoo@comma.16k.sft.m500.sd\endcsname{0.12}
\expandafter\def\csname pzoo@comma.16k.sft.mbpp\endcsname{25.2}
\expandafter\def\csname pzoo@comma.16k.sft.mbpp.sd\endcsname{0.35}
\expandafter\def\csname pzoo@comma.16k.sft.avg\endcsname{11.7}
\expandafter\def\csname pzoo@comma.16k.sft.avg.sd\endcsname{0.04}
\expandafter\def\csname pzoo@comma.16k.sft.gsm8k\endcsname{6.9}
\expandafter\def\csname pzoo@comma.16k.sft.gsm8k.sd\endcsname{0.00}
\expandafter\def\csname pzoo@dclm.4k.base.a24\endcsname{0.0}
\expandafter\def\csname pzoo@dclm.4k.base.a24.sd\endcsname{0.00}
\expandafter\def\csname pzoo@dclm.4k.base.a25\endcsname{0.0}
\expandafter\def\csname pzoo@dclm.4k.base.a25.sd\endcsname{0.00}
\expandafter\def\csname pzoo@dclm.4k.base.amc\endcsname{0.0}
\expandafter\def\csname pzoo@dclm.4k.base.amc.sd\endcsname{0.00}
\expandafter\def\csname pzoo@dclm.4k.base.gpqa\endcsname{19.5}
\expandafter\def\csname pzoo@dclm.4k.base.gpqa.sd\endcsname{0.77}
\expandafter\def\csname pzoo@dclm.4k.base.he\endcsname{0.0}
\expandafter\def\csname pzoo@dclm.4k.base.he.sd\endcsname{0.00}
\expandafter\def\csname pzoo@dclm.4k.base.ife\endcsname{37.0}
\expandafter\def\csname pzoo@dclm.4k.base.ife.sd\endcsname{0.08}
\expandafter\def\csname pzoo@dclm.4k.base.jee\endcsname{0.0}
\expandafter\def\csname pzoo@dclm.4k.base.jee.sd\endcsname{0.00}
\expandafter\def\csname pzoo@dclm.4k.base.lcb\endcsname{0.0}
\expandafter\def\csname pzoo@dclm.4k.base.lcb.sd\endcsname{0.00}
\expandafter\def\csname pzoo@dclm.4k.base.m500\endcsname{0.2}
\expandafter\def\csname pzoo@dclm.4k.base.m500.sd\endcsname{0.00}
\expandafter\def\csname pzoo@dclm.4k.base.mbpp\endcsname{0.0}
\expandafter\def\csname pzoo@dclm.4k.base.mbpp.sd\endcsname{0.00}
\expandafter\def\csname pzoo@dclm.4k.base.avg\endcsname{5.4}
\expandafter\def\csname pzoo@dclm.4k.base.avg.sd\endcsname{0.08}
\expandafter\def\csname pzoo@dclm.4k.base.gsm8k\endcsname{3.0}
\expandafter\def\csname pzoo@dclm.4k.base.gsm8k.sd\endcsname{0.00}
\expandafter\def\csname pzoo@dclm.4k.dpo.a24\endcsname{0.0}
\expandafter\def\csname pzoo@dclm.4k.dpo.a24.sd\endcsname{0.00}
\expandafter\def\csname pzoo@dclm.4k.dpo.a25\endcsname{0.0}
\expandafter\def\csname pzoo@dclm.4k.dpo.a25.sd\endcsname{0.00}
\expandafter\def\csname pzoo@dclm.4k.dpo.amc\endcsname{1.7}
\expandafter\def\csname pzoo@dclm.4k.dpo.amc.sd\endcsname{1.44}
\expandafter\def\csname pzoo@dclm.4k.dpo.gpqa\endcsname{20.7}
\expandafter\def\csname pzoo@dclm.4k.dpo.gpqa.sd\endcsname{0.00}
\expandafter\def\csname pzoo@dclm.4k.dpo.he\endcsname{6.7}
\expandafter\def\csname pzoo@dclm.4k.dpo.he.sd\endcsname{0.00}
\expandafter\def\csname pzoo@dclm.4k.dpo.ife\endcsname{41.3}
\expandafter\def\csname pzoo@dclm.4k.dpo.ife.sd\endcsname{0.08}
\expandafter\def\csname pzoo@dclm.4k.dpo.jee\endcsname{0.5}
\expandafter\def\csname pzoo@dclm.4k.dpo.jee.sd\endcsname{0.03}
\expandafter\def\csname pzoo@dclm.4k.dpo.lcb\endcsname{0.0}
\expandafter\def\csname pzoo@dclm.4k.dpo.lcb.sd\endcsname{0.00}
\expandafter\def\csname pzoo@dclm.4k.dpo.m500\endcsname{1.1}
\expandafter\def\csname pzoo@dclm.4k.dpo.m500.sd\endcsname{0.23}
\expandafter\def\csname pzoo@dclm.4k.dpo.mbpp\endcsname{5.6}
\expandafter\def\csname pzoo@dclm.4k.dpo.mbpp.sd\endcsname{0.00}
\expandafter\def\csname pzoo@dclm.4k.dpo.avg\endcsname{7.5}
\expandafter\def\csname pzoo@dclm.4k.dpo.avg.sd\endcsname{0.15}
\expandafter\def\csname pzoo@dclm.4k.dpo.gsm8k\endcsname{4.6}
\expandafter\def\csname pzoo@dclm.4k.dpo.gsm8k.sd\endcsname{0.00}
\expandafter\def\csname pzoo@dclm.4k.sft.a24\endcsname{0.0}
\expandafter\def\csname pzoo@dclm.4k.sft.a24.sd\endcsname{0.00}
\expandafter\def\csname pzoo@dclm.4k.sft.a25\endcsname{0.0}
\expandafter\def\csname pzoo@dclm.4k.sft.a25.sd\endcsname{0.00}
\expandafter\def\csname pzoo@dclm.4k.sft.amc\endcsname{0.0}
\expandafter\def\csname pzoo@dclm.4k.sft.amc.sd\endcsname{0.00}
\expandafter\def\csname pzoo@dclm.4k.sft.gpqa\endcsname{21.7}
\expandafter\def\csname pzoo@dclm.4k.sft.gpqa.sd\endcsname{0.00}
\expandafter\def\csname pzoo@dclm.4k.sft.he\endcsname{6.7}
\expandafter\def\csname pzoo@dclm.4k.sft.he.sd\endcsname{0.00}
\expandafter\def\csname pzoo@dclm.4k.sft.ife\endcsname{39.5}
\expandafter\def\csname pzoo@dclm.4k.sft.ife.sd\endcsname{0.23}
\expandafter\def\csname pzoo@dclm.4k.sft.jee\endcsname{1.1}
\expandafter\def\csname pzoo@dclm.4k.sft.jee.sd\endcsname{0.49}
\expandafter\def\csname pzoo@dclm.4k.sft.lcb\endcsname{0.0}
\expandafter\def\csname pzoo@dclm.4k.sft.lcb.sd\endcsname{0.00}
\expandafter\def\csname pzoo@dclm.4k.sft.m500\endcsname{0.8}
\expandafter\def\csname pzoo@dclm.4k.sft.m500.sd\endcsname{0.00}
\expandafter\def\csname pzoo@dclm.4k.sft.mbpp\endcsname{5.4}
\expandafter\def\csname pzoo@dclm.4k.sft.mbpp.sd\endcsname{0.35}
\expandafter\def\csname pzoo@dclm.4k.sft.avg\endcsname{7.3}
\expandafter\def\csname pzoo@dclm.4k.sft.avg.sd\endcsname{0.02}
\expandafter\def\csname pzoo@dclm.4k.sft.gsm8k\endcsname{5.2}
\expandafter\def\csname pzoo@dclm.4k.sft.gsm8k.sd\endcsname{0.00}
\expandafter\def\csname pzoo@dclm.16k.base.a24\endcsname{0.0}
\expandafter\def\csname pzoo@dclm.16k.base.a24.sd\endcsname{0.00}
\expandafter\def\csname pzoo@dclm.16k.base.a25\endcsname{0.0}
\expandafter\def\csname pzoo@dclm.16k.base.a25.sd\endcsname{0.00}
\expandafter\def\csname pzoo@dclm.16k.base.amc\endcsname{1.7}
\expandafter\def\csname pzoo@dclm.16k.base.amc.sd\endcsname{1.44}
\expandafter\def\csname pzoo@dclm.16k.base.gpqa\endcsname{23.7}
\expandafter\def\csname pzoo@dclm.16k.base.gpqa.sd\endcsname{0.00}
\expandafter\def\csname pzoo@dclm.16k.base.he\endcsname{0.4}
\expandafter\def\csname pzoo@dclm.16k.base.he.sd\endcsname{0.35}
\expandafter\def\csname pzoo@dclm.16k.base.ife\endcsname{39.2}
\expandafter\def\csname pzoo@dclm.16k.base.ife.sd\endcsname{0.15}
\expandafter\def\csname pzoo@dclm.16k.base.jee\endcsname{5.0}
\expandafter\def\csname pzoo@dclm.16k.base.jee.sd\endcsname{0.16}
\expandafter\def\csname pzoo@dclm.16k.base.lcb\endcsname{0.3}
\expandafter\def\csname pzoo@dclm.16k.base.lcb.sd\endcsname{0.00}
\expandafter\def\csname pzoo@dclm.16k.base.m500\endcsname{1.5}
\expandafter\def\csname pzoo@dclm.16k.base.m500.sd\endcsname{0.12}
\expandafter\def\csname pzoo@dclm.16k.base.mbpp\endcsname{4.4}
\expandafter\def\csname pzoo@dclm.16k.base.mbpp.sd\endcsname{0.00}
\expandafter\def\csname pzoo@dclm.16k.base.avg\endcsname{7.5}
\expandafter\def\csname pzoo@dclm.16k.base.avg.sd\endcsname{0.13}
\expandafter\def\csname pzoo@dclm.16k.base.gsm8k\endcsname{5.8}
\expandafter\def\csname pzoo@dclm.16k.base.gsm8k.sd\endcsname{0.00}
\expandafter\def\csname pzoo@dclm.16k.dpo.a24\endcsname{0.0}
\expandafter\def\csname pzoo@dclm.16k.dpo.a24.sd\endcsname{0.00}
\expandafter\def\csname pzoo@dclm.16k.dpo.a25\endcsname{0.0}
\expandafter\def\csname pzoo@dclm.16k.dpo.a25.sd\endcsname{0.00}
\expandafter\def\csname pzoo@dclm.16k.dpo.amc\endcsname{0.0}
\expandafter\def\csname pzoo@dclm.16k.dpo.amc.sd\endcsname{0.00}
\expandafter\def\csname pzoo@dclm.16k.dpo.gpqa\endcsname{25.8}
\expandafter\def\csname pzoo@dclm.16k.dpo.gpqa.sd\endcsname{0.51}
\expandafter\def\csname pzoo@dclm.16k.dpo.he\endcsname{6.1}
\expandafter\def\csname pzoo@dclm.16k.dpo.he.sd\endcsname{0.00}
\expandafter\def\csname pzoo@dclm.16k.dpo.ife\endcsname{44.1}
\expandafter\def\csname pzoo@dclm.16k.dpo.ife.sd\endcsname{0.45}
\expandafter\def\csname pzoo@dclm.16k.dpo.jee\endcsname{1.1}
\expandafter\def\csname pzoo@dclm.16k.dpo.jee.sd\endcsname{0.56}
\expandafter\def\csname pzoo@dclm.16k.dpo.lcb\endcsname{0.0}
\expandafter\def\csname pzoo@dclm.16k.dpo.lcb.sd\endcsname{0.00}
\expandafter\def\csname pzoo@dclm.16k.dpo.m500\endcsname{1.4}
\expandafter\def\csname pzoo@dclm.16k.dpo.m500.sd\endcsname{0.00}
\expandafter\def\csname pzoo@dclm.16k.dpo.mbpp\endcsname{4.9}
\expandafter\def\csname pzoo@dclm.16k.dpo.mbpp.sd\endcsname{0.12}
\expandafter\def\csname pzoo@dclm.16k.dpo.avg\endcsname{8.2}
\expandafter\def\csname pzoo@dclm.16k.dpo.avg.sd\endcsname{0.08}
\expandafter\def\csname pzoo@dclm.16k.dpo.gsm8k\endcsname{7.1}
\expandafter\def\csname pzoo@dclm.16k.dpo.gsm8k.sd\endcsname{0.00}
\expandafter\def\csname pzoo@dclm.16k.sft.a24\endcsname{0.0}
\expandafter\def\csname pzoo@dclm.16k.sft.a24.sd\endcsname{0.00}
\expandafter\def\csname pzoo@dclm.16k.sft.a25\endcsname{0.0}
\expandafter\def\csname pzoo@dclm.16k.sft.a25.sd\endcsname{0.00}
\expandafter\def\csname pzoo@dclm.16k.sft.amc\endcsname{0.8}
\expandafter\def\csname pzoo@dclm.16k.sft.amc.sd\endcsname{1.44}
\expandafter\def\csname pzoo@dclm.16k.sft.gpqa\endcsname{25.4}
\expandafter\def\csname pzoo@dclm.16k.sft.gpqa.sd\endcsname{0.29}
\expandafter\def\csname pzoo@dclm.16k.sft.he\endcsname{6.3}
\expandafter\def\csname pzoo@dclm.16k.sft.he.sd\endcsname{0.35}
\expandafter\def\csname pzoo@dclm.16k.sft.ife\endcsname{41.9}
\expandafter\def\csname pzoo@dclm.16k.sft.ife.sd\endcsname{0.53}
\expandafter\def\csname pzoo@dclm.16k.sft.jee\endcsname{1.1}
\expandafter\def\csname pzoo@dclm.16k.sft.jee.sd\endcsname{0.12}
\expandafter\def\csname pzoo@dclm.16k.sft.lcb\endcsname{0.0}
\expandafter\def\csname pzoo@dclm.16k.sft.lcb.sd\endcsname{0.00}
\expandafter\def\csname pzoo@dclm.16k.sft.m500\endcsname{1.3}
\expandafter\def\csname pzoo@dclm.16k.sft.m500.sd\endcsname{0.12}
\expandafter\def\csname pzoo@dclm.16k.sft.mbpp\endcsname{4.9}
\expandafter\def\csname pzoo@dclm.16k.sft.mbpp.sd\endcsname{0.12}
\expandafter\def\csname pzoo@dclm.16k.sft.avg\endcsname{8.1}
\expandafter\def\csname pzoo@dclm.16k.sft.avg.sd\endcsname{0.19}
\expandafter\def\csname pzoo@dclm.16k.sft.gsm8k\endcsname{7.2}
\expandafter\def\csname pzoo@dclm.16k.sft.gsm8k.sd\endcsname{0.00}
\expandafter\def\csname pzoo@fineweb.4k.base.a24\endcsname{0.0}
\expandafter\def\csname pzoo@fineweb.4k.base.a24.sd\endcsname{0.00}
\expandafter\def\csname pzoo@fineweb.4k.base.a25\endcsname{0.0}
\expandafter\def\csname pzoo@fineweb.4k.base.a25.sd\endcsname{0.00}
\expandafter\def\csname pzoo@fineweb.4k.base.amc\endcsname{0.0}
\expandafter\def\csname pzoo@fineweb.4k.base.amc.sd\endcsname{0.00}
\expandafter\def\csname pzoo@fineweb.4k.base.gpqa\endcsname{25.1}
\expandafter\def\csname pzoo@fineweb.4k.base.gpqa.sd\endcsname{0.58}
\expandafter\def\csname pzoo@fineweb.4k.base.he\endcsname{0.0}
\expandafter\def\csname pzoo@fineweb.4k.base.he.sd\endcsname{0.00}
\expandafter\def\csname pzoo@fineweb.4k.base.ife\endcsname{34.7}
\expandafter\def\csname pzoo@fineweb.4k.base.ife.sd\endcsname{0.00}
\expandafter\def\csname pzoo@fineweb.4k.base.jee\endcsname{0.0}
\expandafter\def\csname pzoo@fineweb.4k.base.jee.sd\endcsname{0.00}
\expandafter\def\csname pzoo@fineweb.4k.base.lcb\endcsname{0.0}
\expandafter\def\csname pzoo@fineweb.4k.base.lcb.sd\endcsname{0.00}
\expandafter\def\csname pzoo@fineweb.4k.base.m500\endcsname{0.0}
\expandafter\def\csname pzoo@fineweb.4k.base.m500.sd\endcsname{0.00}
\expandafter\def\csname pzoo@fineweb.4k.base.mbpp\endcsname{0.0}
\expandafter\def\csname pzoo@fineweb.4k.base.mbpp.sd\endcsname{0.00}
\expandafter\def\csname pzoo@fineweb.4k.base.avg\endcsname{5.7}
\expandafter\def\csname pzoo@fineweb.4k.base.avg.sd\endcsname{0.05}
\expandafter\def\csname pzoo@fineweb.4k.base.gsm8k\endcsname{3.2}
\expandafter\def\csname pzoo@fineweb.4k.base.gsm8k.sd\endcsname{0.00}
\expandafter\def\csname pzoo@fineweb.4k.dpo.a24\endcsname{0.0}
\expandafter\def\csname pzoo@fineweb.4k.dpo.a24.sd\endcsname{0.00}
\expandafter\def\csname pzoo@fineweb.4k.dpo.a25\endcsname{0.0}
\expandafter\def\csname pzoo@fineweb.4k.dpo.a25.sd\endcsname{0.00}
\expandafter\def\csname pzoo@fineweb.4k.dpo.amc\endcsname{2.5}
\expandafter\def\csname pzoo@fineweb.4k.dpo.amc.sd\endcsname{0.00}
\expandafter\def\csname pzoo@fineweb.4k.dpo.gpqa\endcsname{25.9}
\expandafter\def\csname pzoo@fineweb.4k.dpo.gpqa.sd\endcsname{0.29}
\expandafter\def\csname pzoo@fineweb.4k.dpo.he\endcsname{2.4}
\expandafter\def\csname pzoo@fineweb.4k.dpo.he.sd\endcsname{0.00}
\expandafter\def\csname pzoo@fineweb.4k.dpo.ife\endcsname{33.9}
\expandafter\def\csname pzoo@fineweb.4k.dpo.ife.sd\endcsname{0.45}
\expandafter\def\csname pzoo@fineweb.4k.dpo.jee\endcsname{1.6}
\expandafter\def\csname pzoo@fineweb.4k.dpo.jee.sd\endcsname{0.17}
\expandafter\def\csname pzoo@fineweb.4k.dpo.lcb\endcsname{0.0}
\expandafter\def\csname pzoo@fineweb.4k.dpo.lcb.sd\endcsname{0.00}
\expandafter\def\csname pzoo@fineweb.4k.dpo.m500\endcsname{1.7}
\expandafter\def\csname pzoo@fineweb.4k.dpo.m500.sd\endcsname{0.31}
\expandafter\def\csname pzoo@fineweb.4k.dpo.mbpp\endcsname{1.9}
\expandafter\def\csname pzoo@fineweb.4k.dpo.mbpp.sd\endcsname{0.12}
\expandafter\def\csname pzoo@fineweb.4k.dpo.avg\endcsname{7.0}
\expandafter\def\csname pzoo@fineweb.4k.dpo.avg.sd\endcsname{0.06}
\expandafter\def\csname pzoo@fineweb.4k.dpo.gsm8k\endcsname{6.7}
\expandafter\def\csname pzoo@fineweb.4k.dpo.gsm8k.sd\endcsname{0.00}
\expandafter\def\csname pzoo@fineweb.4k.sft.a24\endcsname{0.0}
\expandafter\def\csname pzoo@fineweb.4k.sft.a24.sd\endcsname{0.00}
\expandafter\def\csname pzoo@fineweb.4k.sft.a25\endcsname{0.0}
\expandafter\def\csname pzoo@fineweb.4k.sft.a25.sd\endcsname{0.00}
\expandafter\def\csname pzoo@fineweb.4k.sft.amc\endcsname{0.0}
\expandafter\def\csname pzoo@fineweb.4k.sft.amc.sd\endcsname{0.00}
\expandafter\def\csname pzoo@fineweb.4k.sft.gpqa\endcsname{26.9}
\expandafter\def\csname pzoo@fineweb.4k.sft.gpqa.sd\endcsname{0.58}
\expandafter\def\csname pzoo@fineweb.4k.sft.he\endcsname{2.4}
\expandafter\def\csname pzoo@fineweb.4k.sft.he.sd\endcsname{0.00}
\expandafter\def\csname pzoo@fineweb.4k.sft.ife\endcsname{34.1}
\expandafter\def\csname pzoo@fineweb.4k.sft.ife.sd\endcsname{0.00}
\expandafter\def\csname pzoo@fineweb.4k.sft.jee\endcsname{1.6}
\expandafter\def\csname pzoo@fineweb.4k.sft.jee.sd\endcsname{0.46}
\expandafter\def\csname pzoo@fineweb.4k.sft.lcb\endcsname{0.0}
\expandafter\def\csname pzoo@fineweb.4k.sft.lcb.sd\endcsname{0.00}
\expandafter\def\csname pzoo@fineweb.4k.sft.m500\endcsname{2.1}
\expandafter\def\csname pzoo@fineweb.4k.sft.m500.sd\endcsname{0.12}
\expandafter\def\csname pzoo@fineweb.4k.sft.mbpp\endcsname{2.3}
\expandafter\def\csname pzoo@fineweb.4k.sft.mbpp.sd\endcsname{0.23}
\expandafter\def\csname pzoo@fineweb.4k.sft.avg\endcsname{6.9}
\expandafter\def\csname pzoo@fineweb.4k.sft.avg.sd\endcsname{0.08}
\expandafter\def\csname pzoo@fineweb.4k.sft.gsm8k\endcsname{7.1}
\expandafter\def\csname pzoo@fineweb.4k.sft.gsm8k.sd\endcsname{0.00}
\expandafter\def\csname pzoo@fineweb.16k.base.a24\endcsname{0.0}
\expandafter\def\csname pzoo@fineweb.16k.base.a24.sd\endcsname{0.00}
\expandafter\def\csname pzoo@fineweb.16k.base.a25\endcsname{0.0}
\expandafter\def\csname pzoo@fineweb.16k.base.a25.sd\endcsname{0.00}
\expandafter\def\csname pzoo@fineweb.16k.base.amc\endcsname{5.0}
\expandafter\def\csname pzoo@fineweb.16k.base.amc.sd\endcsname{0.00}
\expandafter\def\csname pzoo@fineweb.16k.base.gpqa\endcsname{25.4}
\expandafter\def\csname pzoo@fineweb.16k.base.gpqa.sd\endcsname{0.29}
\expandafter\def\csname pzoo@fineweb.16k.base.he\endcsname{3.7}
\expandafter\def\csname pzoo@fineweb.16k.base.he.sd\endcsname{0.00}
\expandafter\def\csname pzoo@fineweb.16k.base.ife\endcsname{38.1}
\expandafter\def\csname pzoo@fineweb.16k.base.ife.sd\endcsname{0.65}
\expandafter\def\csname pzoo@fineweb.16k.base.jee\endcsname{7.9}
\expandafter\def\csname pzoo@fineweb.16k.base.jee.sd\endcsname{1.02}
\expandafter\def\csname pzoo@fineweb.16k.base.lcb\endcsname{0.0}
\expandafter\def\csname pzoo@fineweb.16k.base.lcb.sd\endcsname{0.00}
\expandafter\def\csname pzoo@fineweb.16k.base.m500\endcsname{1.8}
\expandafter\def\csname pzoo@fineweb.16k.base.m500.sd\endcsname{0.20}
\expandafter\def\csname pzoo@fineweb.16k.base.mbpp\endcsname{1.7}
\expandafter\def\csname pzoo@fineweb.16k.base.mbpp.sd\endcsname{0.23}
\expandafter\def\csname pzoo@fineweb.16k.base.avg\endcsname{8.3}
\expandafter\def\csname pzoo@fineweb.16k.base.avg.sd\endcsname{0.10}
\expandafter\def\csname pzoo@fineweb.16k.base.gsm8k\endcsname{8.1}
\expandafter\def\csname pzoo@fineweb.16k.base.gsm8k.sd\endcsname{0.00}
\expandafter\def\csname pzoo@fineweb.16k.dpo.a24\endcsname{0.0}
\expandafter\def\csname pzoo@fineweb.16k.dpo.a24.sd\endcsname{0.00}
\expandafter\def\csname pzoo@fineweb.16k.dpo.a25\endcsname{3.3}
\expandafter\def\csname pzoo@fineweb.16k.dpo.a25.sd\endcsname{0.00}
\expandafter\def\csname pzoo@fineweb.16k.dpo.amc\endcsname{0.0}
\expandafter\def\csname pzoo@fineweb.16k.dpo.amc.sd\endcsname{0.00}
\expandafter\def\csname pzoo@fineweb.16k.dpo.gpqa\endcsname{23.9}
\expandafter\def\csname pzoo@fineweb.16k.dpo.gpqa.sd\endcsname{0.29}
\expandafter\def\csname pzoo@fineweb.16k.dpo.he\endcsname{4.9}
\expandafter\def\csname pzoo@fineweb.16k.dpo.he.sd\endcsname{0.00}
\expandafter\def\csname pzoo@fineweb.16k.dpo.ife\endcsname{40.7}
\expandafter\def\csname pzoo@fineweb.16k.dpo.ife.sd\endcsname{0.53}
\expandafter\def\csname pzoo@fineweb.16k.dpo.jee\endcsname{2.7}
\expandafter\def\csname pzoo@fineweb.16k.dpo.jee.sd\endcsname{0.54}
\expandafter\def\csname pzoo@fineweb.16k.dpo.lcb\endcsname{0.1}
\expandafter\def\csname pzoo@fineweb.16k.dpo.lcb.sd\endcsname{0.16}
\expandafter\def\csname pzoo@fineweb.16k.dpo.m500\endcsname{3.3}
\expandafter\def\csname pzoo@fineweb.16k.dpo.m500.sd\endcsname{0.12}
\expandafter\def\csname pzoo@fineweb.16k.dpo.mbpp\endcsname{2.5}
\expandafter\def\csname pzoo@fineweb.16k.dpo.mbpp.sd\endcsname{0.12}
\expandafter\def\csname pzoo@fineweb.16k.dpo.avg\endcsname{8.2}
\expandafter\def\csname pzoo@fineweb.16k.dpo.avg.sd\endcsname{0.07}
\expandafter\def\csname pzoo@fineweb.16k.dpo.gsm8k\endcsname{9.2}
\expandafter\def\csname pzoo@fineweb.16k.dpo.gsm8k.sd\endcsname{0.00}
\expandafter\def\csname pzoo@fineweb.16k.sft.a24\endcsname{0.0}
\expandafter\def\csname pzoo@fineweb.16k.sft.a24.sd\endcsname{0.00}
\expandafter\def\csname pzoo@fineweb.16k.sft.a25\endcsname{0.0}
\expandafter\def\csname pzoo@fineweb.16k.sft.a25.sd\endcsname{0.00}
\expandafter\def\csname pzoo@fineweb.16k.sft.amc\endcsname{0.0}
\expandafter\def\csname pzoo@fineweb.16k.sft.amc.sd\endcsname{0.00}
\expandafter\def\csname pzoo@fineweb.16k.sft.gpqa\endcsname{23.6}
\expandafter\def\csname pzoo@fineweb.16k.sft.gpqa.sd\endcsname{0.58}
\expandafter\def\csname pzoo@fineweb.16k.sft.he\endcsname{4.9}
\expandafter\def\csname pzoo@fineweb.16k.sft.he.sd\endcsname{0.00}
\expandafter\def\csname pzoo@fineweb.16k.sft.ife\endcsname{39.2}
\expandafter\def\csname pzoo@fineweb.16k.sft.ife.sd\endcsname{0.27}
\expandafter\def\csname pzoo@fineweb.16k.sft.jee\endcsname{2.4}
\expandafter\def\csname pzoo@fineweb.16k.sft.jee.sd\endcsname{0.40}
\expandafter\def\csname pzoo@fineweb.16k.sft.lcb\endcsname{0.0}
\expandafter\def\csname pzoo@fineweb.16k.sft.lcb.sd\endcsname{0.00}
\expandafter\def\csname pzoo@fineweb.16k.sft.m500\endcsname{3.1}
\expandafter\def\csname pzoo@fineweb.16k.sft.m500.sd\endcsname{0.12}
\expandafter\def\csname pzoo@fineweb.16k.sft.mbpp\endcsname{2.5}
\expandafter\def\csname pzoo@fineweb.16k.sft.mbpp.sd\endcsname{0.23}
\expandafter\def\csname pzoo@fineweb.16k.sft.avg\endcsname{7.7}
\expandafter\def\csname pzoo@fineweb.16k.sft.avg.sd\endcsname{0.07}
\expandafter\def\csname pzoo@fineweb.16k.sft.gsm8k\endcsname{8.7}
\expandafter\def\csname pzoo@fineweb.16k.sft.gsm8k.sd\endcsname{0.00}
\expandafter\def\csname pzoo@mv.4k.base.a24\endcsname{0.0}
\expandafter\def\csname pzoo@mv.4k.base.a24.sd\endcsname{0.00}
\expandafter\def\csname pzoo@mv.4k.base.a25\endcsname{7.8}
\expandafter\def\csname pzoo@mv.4k.base.a25.sd\endcsname{5.09}
\expandafter\def\csname pzoo@mv.4k.base.amc\endcsname{5.0}
\expandafter\def\csname pzoo@mv.4k.base.amc.sd\endcsname{0.00}
\expandafter\def\csname pzoo@mv.4k.base.gpqa\endcsname{24.4}
\expandafter\def\csname pzoo@mv.4k.base.gpqa.sd\endcsname{0.77}
\expandafter\def\csname pzoo@mv.4k.base.he\endcsname{13.6}
\expandafter\def\csname pzoo@mv.4k.base.he.sd\endcsname{0.93}
\expandafter\def\csname pzoo@mv.4k.base.ife\endcsname{34.7}
\expandafter\def\csname pzoo@mv.4k.base.ife.sd\endcsname{0.13}
\expandafter\def\csname pzoo@mv.4k.base.jee\endcsname{2.9}
\expandafter\def\csname pzoo@mv.4k.base.jee.sd\endcsname{0.51}
\expandafter\def\csname pzoo@mv.4k.base.lcb\endcsname{7.7}
\expandafter\def\csname pzoo@mv.4k.base.lcb.sd\endcsname{0.16}
\expandafter\def\csname pzoo@mv.4k.base.m500\endcsname{17.8}
\expandafter\def\csname pzoo@mv.4k.base.m500.sd\endcsname{0.72}
\expandafter\def\csname pzoo@mv.4k.base.mbpp\endcsname{19.5}
\expandafter\def\csname pzoo@mv.4k.base.mbpp.sd\endcsname{0.12}
\expandafter\def\csname pzoo@mv.4k.base.avg\endcsname{17.0}
\expandafter\def\csname pzoo@mv.4k.base.avg.sd\endcsname{0.38}
\expandafter\def\csname pzoo@mv.4k.base.gsm8k\endcsname{54.1}
\expandafter\def\csname pzoo@mv.4k.base.gsm8k.sd\endcsname{0.00}
\expandafter\def\csname pzoo@mv.4k.dpo.a24\endcsname{0.0}
\expandafter\def\csname pzoo@mv.4k.dpo.a24.sd\endcsname{0.00}
\expandafter\def\csname pzoo@mv.4k.dpo.a25\endcsname{3.3}
\expandafter\def\csname pzoo@mv.4k.dpo.a25.sd\endcsname{0.00}
\expandafter\def\csname pzoo@mv.4k.dpo.amc\endcsname{10.8}
\expandafter\def\csname pzoo@mv.4k.dpo.amc.sd\endcsname{1.44}
\expandafter\def\csname pzoo@mv.4k.dpo.gpqa\endcsname{21.2}
\expandafter\def\csname pzoo@mv.4k.dpo.gpqa.sd\endcsname{0.00}
\expandafter\def\csname pzoo@mv.4k.dpo.he\endcsname{47.4}
\expandafter\def\csname pzoo@mv.4k.dpo.he.sd\endcsname{0.35}
\expandafter\def\csname pzoo@mv.4k.dpo.ife\endcsname{49.8}
\expandafter\def\csname pzoo@mv.4k.dpo.ife.sd\endcsname{0.08}
\expandafter\def\csname pzoo@mv.4k.dpo.jee\endcsname{4.5}
\expandafter\def\csname pzoo@mv.4k.dpo.jee.sd\endcsname{0.34}
\expandafter\def\csname pzoo@mv.4k.dpo.lcb\endcsname{1.0}
\expandafter\def\csname pzoo@mv.4k.dpo.lcb.sd\endcsname{0.16}
\expandafter\def\csname pzoo@mv.4k.dpo.m500\endcsname{30.5}
\expandafter\def\csname pzoo@mv.4k.dpo.m500.sd\endcsname{0.12}
\expandafter\def\csname pzoo@mv.4k.dpo.mbpp\endcsname{41.2}
\expandafter\def\csname pzoo@mv.4k.dpo.mbpp.sd\endcsname{0.20}
\expandafter\def\csname pzoo@mv.4k.dpo.avg\endcsname{23.6}
\expandafter\def\csname pzoo@mv.4k.dpo.avg.sd\endcsname{0.17}
\expandafter\def\csname pzoo@mv.4k.dpo.gsm8k\endcsname{50.2}
\expandafter\def\csname pzoo@mv.4k.dpo.gsm8k.sd\endcsname{0.00}
\expandafter\def\csname pzoo@mv.4k.sft.a24\endcsname{0.0}
\expandafter\def\csname pzoo@mv.4k.sft.a24.sd\endcsname{0.00}
\expandafter\def\csname pzoo@mv.4k.sft.a25\endcsname{0.0}
\expandafter\def\csname pzoo@mv.4k.sft.a25.sd\endcsname{0.00}
\expandafter\def\csname pzoo@mv.4k.sft.amc\endcsname{12.5}
\expandafter\def\csname pzoo@mv.4k.sft.amc.sd\endcsname{0.00}
\expandafter\def\csname pzoo@mv.4k.sft.gpqa\endcsname{20.7}
\expandafter\def\csname pzoo@mv.4k.sft.gpqa.sd\endcsname{0.87}
\expandafter\def\csname pzoo@mv.4k.sft.he\endcsname{44.3}
\expandafter\def\csname pzoo@mv.4k.sft.he.sd\endcsname{0.70}
\expandafter\def\csname pzoo@mv.4k.sft.ife\endcsname{48.0}
\expandafter\def\csname pzoo@mv.4k.sft.ife.sd\endcsname{0.08}
\expandafter\def\csname pzoo@mv.4k.sft.jee\endcsname{3.7}
\expandafter\def\csname pzoo@mv.4k.sft.jee.sd\endcsname{0.55}
\expandafter\def\csname pzoo@mv.4k.sft.lcb\endcsname{1.2}
\expandafter\def\csname pzoo@mv.4k.sft.lcb.sd\endcsname{0.16}
\expandafter\def\csname pzoo@mv.4k.sft.m500\endcsname{29.5}
\expandafter\def\csname pzoo@mv.4k.sft.m500.sd\endcsname{0.23}
\expandafter\def\csname pzoo@mv.4k.sft.mbpp\endcsname{39.9}
\expandafter\def\csname pzoo@mv.4k.sft.mbpp.sd\endcsname{0.23}
\expandafter\def\csname pzoo@mv.4k.sft.avg\endcsname{22.7}
\expandafter\def\csname pzoo@mv.4k.sft.avg.sd\endcsname{0.14}
\expandafter\def\csname pzoo@mv.4k.sft.gsm8k\endcsname{49.9}
\expandafter\def\csname pzoo@mv.4k.sft.gsm8k.sd\endcsname{0.00}
\expandafter\def\csname pzoo@mv.16k.base.a24\endcsname{1.1}
\expandafter\def\csname pzoo@mv.16k.base.a24.sd\endcsname{1.92}
\expandafter\def\csname pzoo@mv.16k.base.a25\endcsname{3.3}
\expandafter\def\csname pzoo@mv.16k.base.a25.sd\endcsname{0.00}
\expandafter\def\csname pzoo@mv.16k.base.amc\endcsname{23.3}
\expandafter\def\csname pzoo@mv.16k.base.amc.sd\endcsname{8.04}
\expandafter\def\csname pzoo@mv.16k.base.gpqa\endcsname{23.4}
\expandafter\def\csname pzoo@mv.16k.base.gpqa.sd\endcsname{0.29}
\expandafter\def\csname pzoo@mv.16k.base.he\endcsname{54.1}
\expandafter\def\csname pzoo@mv.16k.base.he.sd\endcsname{0.35}
\expandafter\def\csname pzoo@mv.16k.base.ife\endcsname{47.7}
\expandafter\def\csname pzoo@mv.16k.base.ife.sd\endcsname{0.34}
\expandafter\def\csname pzoo@mv.16k.base.jee\endcsname{8.0}
\expandafter\def\csname pzoo@mv.16k.base.jee.sd\endcsname{0.24}
\expandafter\def\csname pzoo@mv.16k.base.lcb\endcsname{11.5}
\expandafter\def\csname pzoo@mv.16k.base.lcb.sd\endcsname{0.16}
\expandafter\def\csname pzoo@mv.16k.base.m500\endcsname{47.0}
\expandafter\def\csname pzoo@mv.16k.base.m500.sd\endcsname{0.53}
\expandafter\def\csname pzoo@mv.16k.base.mbpp\endcsname{40.1}
\expandafter\def\csname pzoo@mv.16k.base.mbpp.sd\endcsname{0.23}
\expandafter\def\csname pzoo@mv.16k.base.avg\endcsname{29.1}
\expandafter\def\csname pzoo@mv.16k.base.avg.sd\endcsname{0.69}
\expandafter\def\csname pzoo@mv.16k.base.gsm8k\endcsname{60.0}
\expandafter\def\csname pzoo@mv.16k.base.gsm8k.sd\endcsname{0.00}
\expandafter\def\csname pzoo@mv.16k.dpo.a24\endcsname{3.3}
\expandafter\def\csname pzoo@mv.16k.dpo.a24.sd\endcsname{0.00}
\expandafter\def\csname pzoo@mv.16k.dpo.a25\endcsname{1.1}
\expandafter\def\csname pzoo@mv.16k.dpo.a25.sd\endcsname{1.92}
\expandafter\def\csname pzoo@mv.16k.dpo.amc\endcsname{17.5}
\expandafter\def\csname pzoo@mv.16k.dpo.amc.sd\endcsname{0.00}
\expandafter\def\csname pzoo@mv.16k.dpo.gpqa\endcsname{23.4}
\expandafter\def\csname pzoo@mv.16k.dpo.gpqa.sd\endcsname{0.29}
\expandafter\def\csname pzoo@mv.16k.dpo.he\endcsname{52.6}
\expandafter\def\csname pzoo@mv.16k.dpo.he.sd\endcsname{0.70}
\expandafter\def\csname pzoo@mv.16k.dpo.ife\endcsname{52.6}
\expandafter\def\csname pzoo@mv.16k.dpo.ife.sd\endcsname{0.60}
\expandafter\def\csname pzoo@mv.16k.dpo.jee\endcsname{6.2}
\expandafter\def\csname pzoo@mv.16k.dpo.jee.sd\endcsname{0.20}
\expandafter\def\csname pzoo@mv.16k.dpo.lcb\endcsname{9.4}
\expandafter\def\csname pzoo@mv.16k.dpo.lcb.sd\endcsname{0.31}
\expandafter\def\csname pzoo@mv.16k.dpo.m500\endcsname{37.0}
\expandafter\def\csname pzoo@mv.16k.dpo.m500.sd\endcsname{0.80}
\expandafter\def\csname pzoo@mv.16k.dpo.mbpp\endcsname{40.3}
\expandafter\def\csname pzoo@mv.16k.dpo.mbpp.sd\endcsname{0.12}
\expandafter\def\csname pzoo@mv.16k.dpo.avg\endcsname{26.9}
\expandafter\def\csname pzoo@mv.16k.dpo.avg.sd\endcsname{0.04}
\expandafter\def\csname pzoo@mv.16k.dpo.gsm8k\endcsname{52.6}
\expandafter\def\csname pzoo@mv.16k.dpo.gsm8k.sd\endcsname{0.00}
\expandafter\def\csname pzoo@mv.16k.sft.a24\endcsname{3.3}
\expandafter\def\csname pzoo@mv.16k.sft.a24.sd\endcsname{0.00}
\expandafter\def\csname pzoo@mv.16k.sft.a25\endcsname{3.3}
\expandafter\def\csname pzoo@mv.16k.sft.a25.sd\endcsname{0.00}
\expandafter\def\csname pzoo@mv.16k.sft.amc\endcsname{15.0}
\expandafter\def\csname pzoo@mv.16k.sft.amc.sd\endcsname{0.00}
\expandafter\def\csname pzoo@mv.16k.sft.gpqa\endcsname{23.4}
\expandafter\def\csname pzoo@mv.16k.sft.gpqa.sd\endcsname{0.29}
\expandafter\def\csname pzoo@mv.16k.sft.he\endcsname{54.1}
\expandafter\def\csname pzoo@mv.16k.sft.he.sd\endcsname{0.35}
\expandafter\def\csname pzoo@mv.16k.sft.ife\endcsname{51.9}
\expandafter\def\csname pzoo@mv.16k.sft.ife.sd\endcsname{0.46}
\expandafter\def\csname pzoo@mv.16k.sft.jee\endcsname{5.1}
\expandafter\def\csname pzoo@mv.16k.sft.jee.sd\endcsname{0.27}
\expandafter\def\csname pzoo@mv.16k.sft.lcb\endcsname{9.7}
\expandafter\def\csname pzoo@mv.16k.sft.lcb.sd\endcsname{0.16}
\expandafter\def\csname pzoo@mv.16k.sft.m500\endcsname{35.0}
\expandafter\def\csname pzoo@mv.16k.sft.m500.sd\endcsname{0.53}
\expandafter\def\csname pzoo@mv.16k.sft.mbpp\endcsname{40.4}
\expandafter\def\csname pzoo@mv.16k.sft.mbpp.sd\endcsname{0.35}
\expandafter\def\csname pzoo@mv.16k.sft.avg\endcsname{26.6}
\expandafter\def\csname pzoo@mv.16k.sft.avg.sd\endcsname{0.11}
\expandafter\def\csname pzoo@mv.16k.sft.gsm8k\endcsname{51.6}
\expandafter\def\csname pzoo@mv.16k.sft.gsm8k.sd\endcsname{0.00}
\expandafter\def\csname pzoo@nemotron.4k.base.a24\endcsname{0.0}
\expandafter\def\csname pzoo@nemotron.4k.base.a24.sd\endcsname{0.00}
\expandafter\def\csname pzoo@nemotron.4k.base.a25\endcsname{0.0}
\expandafter\def\csname pzoo@nemotron.4k.base.a25.sd\endcsname{0.00}
\expandafter\def\csname pzoo@nemotron.4k.base.amc\endcsname{0.0}
\expandafter\def\csname pzoo@nemotron.4k.base.amc.sd\endcsname{0.00}
\expandafter\def\csname pzoo@nemotron.4k.base.gpqa\endcsname{5.7}
\expandafter\def\csname pzoo@nemotron.4k.base.gpqa.sd\endcsname{0.29}
\expandafter\def\csname pzoo@nemotron.4k.base.he\endcsname{0.0}
\expandafter\def\csname pzoo@nemotron.4k.base.he.sd\endcsname{0.00}
\expandafter\def\csname pzoo@nemotron.4k.base.ife\endcsname{29.2}
\expandafter\def\csname pzoo@nemotron.4k.base.ife.sd\endcsname{0.08}
\expandafter\def\csname pzoo@nemotron.4k.base.jee\endcsname{0.0}
\expandafter\def\csname pzoo@nemotron.4k.base.jee.sd\endcsname{0.00}
\expandafter\def\csname pzoo@nemotron.4k.base.lcb\endcsname{0.0}
\expandafter\def\csname pzoo@nemotron.4k.base.lcb.sd\endcsname{0.00}
\expandafter\def\csname pzoo@nemotron.4k.base.m500\endcsname{0.2}
\expandafter\def\csname pzoo@nemotron.4k.base.m500.sd\endcsname{0.00}
\expandafter\def\csname pzoo@nemotron.4k.base.mbpp\endcsname{2.4}
\expandafter\def\csname pzoo@nemotron.4k.base.mbpp.sd\endcsname{0.00}
\expandafter\def\csname pzoo@nemotron.4k.base.avg\endcsname{3.8}
\expandafter\def\csname pzoo@nemotron.4k.base.avg.sd\endcsname{0.02}
\expandafter\def\csname pzoo@nemotron.4k.base.gsm8k\endcsname{4.1}
\expandafter\def\csname pzoo@nemotron.4k.base.gsm8k.sd\endcsname{0.00}
\expandafter\def\csname pzoo@nemotron.4k.dpo.a24\endcsname{0.0}
\expandafter\def\csname pzoo@nemotron.4k.dpo.a24.sd\endcsname{0.00}
\expandafter\def\csname pzoo@nemotron.4k.dpo.a25\endcsname{0.0}
\expandafter\def\csname pzoo@nemotron.4k.dpo.a25.sd\endcsname{0.00}
\expandafter\def\csname pzoo@nemotron.4k.dpo.amc\endcsname{2.5}
\expandafter\def\csname pzoo@nemotron.4k.dpo.amc.sd\endcsname{0.00}
\expandafter\def\csname pzoo@nemotron.4k.dpo.gpqa\endcsname{21.2}
\expandafter\def\csname pzoo@nemotron.4k.dpo.gpqa.sd\endcsname{0.00}
\expandafter\def\csname pzoo@nemotron.4k.dpo.he\endcsname{6.1}
\expandafter\def\csname pzoo@nemotron.4k.dpo.he.sd\endcsname{0.00}
\expandafter\def\csname pzoo@nemotron.4k.dpo.ife\endcsname{39.3}
\expandafter\def\csname pzoo@nemotron.4k.dpo.ife.sd\endcsname{0.40}
\expandafter\def\csname pzoo@nemotron.4k.dpo.jee\endcsname{2.7}
\expandafter\def\csname pzoo@nemotron.4k.dpo.jee.sd\endcsname{0.66}
\expandafter\def\csname pzoo@nemotron.4k.dpo.lcb\endcsname{0.0}
\expandafter\def\csname pzoo@nemotron.4k.dpo.lcb.sd\endcsname{0.00}
\expandafter\def\csname pzoo@nemotron.4k.dpo.m500\endcsname{3.5}
\expandafter\def\csname pzoo@nemotron.4k.dpo.m500.sd\endcsname{0.42}
\expandafter\def\csname pzoo@nemotron.4k.dpo.mbpp\endcsname{5.1}
\expandafter\def\csname pzoo@nemotron.4k.dpo.mbpp.sd\endcsname{0.12}
\expandafter\def\csname pzoo@nemotron.4k.dpo.avg\endcsname{8.0}
\expandafter\def\csname pzoo@nemotron.4k.dpo.avg.sd\endcsname{0.07}
\expandafter\def\csname pzoo@nemotron.4k.dpo.gsm8k\endcsname{8.0}
\expandafter\def\csname pzoo@nemotron.4k.dpo.gsm8k.sd\endcsname{0.00}
\expandafter\def\csname pzoo@nemotron.4k.sft.a24\endcsname{0.0}
\expandafter\def\csname pzoo@nemotron.4k.sft.a24.sd\endcsname{0.00}
\expandafter\def\csname pzoo@nemotron.4k.sft.a25\endcsname{0.0}
\expandafter\def\csname pzoo@nemotron.4k.sft.a25.sd\endcsname{0.00}
\expandafter\def\csname pzoo@nemotron.4k.sft.amc\endcsname{5.0}
\expandafter\def\csname pzoo@nemotron.4k.sft.amc.sd\endcsname{0.00}
\expandafter\def\csname pzoo@nemotron.4k.sft.gpqa\endcsname{20.2}
\expandafter\def\csname pzoo@nemotron.4k.sft.gpqa.sd\endcsname{0.00}
\expandafter\def\csname pzoo@nemotron.4k.sft.he\endcsname{4.9}
\expandafter\def\csname pzoo@nemotron.4k.sft.he.sd\endcsname{0.00}
\expandafter\def\csname pzoo@nemotron.4k.sft.ife\endcsname{38.1}
\expandafter\def\csname pzoo@nemotron.4k.sft.ife.sd\endcsname{0.33}
\expandafter\def\csname pzoo@nemotron.4k.sft.jee\endcsname{2.0}
\expandafter\def\csname pzoo@nemotron.4k.sft.jee.sd\endcsname{0.17}
\expandafter\def\csname pzoo@nemotron.4k.sft.lcb\endcsname{0.0}
\expandafter\def\csname pzoo@nemotron.4k.sft.lcb.sd\endcsname{0.00}
\expandafter\def\csname pzoo@nemotron.4k.sft.m500\endcsname{3.1}
\expandafter\def\csname pzoo@nemotron.4k.sft.m500.sd\endcsname{0.23}
\expandafter\def\csname pzoo@nemotron.4k.sft.mbpp\endcsname{5.5}
\expandafter\def\csname pzoo@nemotron.4k.sft.mbpp.sd\endcsname{0.23}
\expandafter\def\csname pzoo@nemotron.4k.sft.avg\endcsname{7.8}
\expandafter\def\csname pzoo@nemotron.4k.sft.avg.sd\endcsname{0.04}
\expandafter\def\csname pzoo@nemotron.4k.sft.gsm8k\endcsname{6.8}
\expandafter\def\csname pzoo@nemotron.4k.sft.gsm8k.sd\endcsname{0.00}
\expandafter\def\csname pzoo@nemotron.16k.base.a24\endcsname{0.0}
\expandafter\def\csname pzoo@nemotron.16k.base.a24.sd\endcsname{0.00}
\expandafter\def\csname pzoo@nemotron.16k.base.a25\endcsname{0.0}
\expandafter\def\csname pzoo@nemotron.16k.base.a25.sd\endcsname{0.00}
\expandafter\def\csname pzoo@nemotron.16k.base.amc\endcsname{0.0}
\expandafter\def\csname pzoo@nemotron.16k.base.amc.sd\endcsname{0.00}
\expandafter\def\csname pzoo@nemotron.16k.base.gpqa\endcsname{22.7}
\expandafter\def\csname pzoo@nemotron.16k.base.gpqa.sd\endcsname{0.51}
\expandafter\def\csname pzoo@nemotron.16k.base.he\endcsname{1.8}
\expandafter\def\csname pzoo@nemotron.16k.base.he.sd\endcsname{0.00}
\expandafter\def\csname pzoo@nemotron.16k.base.ife\endcsname{39.0}
\expandafter\def\csname pzoo@nemotron.16k.base.ife.sd\endcsname{0.13}
\expandafter\def\csname pzoo@nemotron.16k.base.jee\endcsname{5.6}
\expandafter\def\csname pzoo@nemotron.16k.base.jee.sd\endcsname{1.04}
\expandafter\def\csname pzoo@nemotron.16k.base.lcb\endcsname{0.0}
\expandafter\def\csname pzoo@nemotron.16k.base.lcb.sd\endcsname{0.00}
\expandafter\def\csname pzoo@nemotron.16k.base.m500\endcsname{2.8}
\expandafter\def\csname pzoo@nemotron.16k.base.m500.sd\endcsname{0.35}
\expandafter\def\csname pzoo@nemotron.16k.base.mbpp\endcsname{5.7}
\expandafter\def\csname pzoo@nemotron.16k.base.mbpp.sd\endcsname{0.31}
\expandafter\def\csname pzoo@nemotron.16k.base.avg\endcsname{7.8}
\expandafter\def\csname pzoo@nemotron.16k.base.avg.sd\endcsname{0.07}
\expandafter\def\csname pzoo@nemotron.16k.base.gsm8k\endcsname{8.2}
\expandafter\def\csname pzoo@nemotron.16k.base.gsm8k.sd\endcsname{0.00}
\expandafter\def\csname pzoo@nemotron.16k.dpo.a24\endcsname{0.0}
\expandafter\def\csname pzoo@nemotron.16k.dpo.a24.sd\endcsname{0.00}
\expandafter\def\csname pzoo@nemotron.16k.dpo.a25\endcsname{0.0}
\expandafter\def\csname pzoo@nemotron.16k.dpo.a25.sd\endcsname{0.00}
\expandafter\def\csname pzoo@nemotron.16k.dpo.amc\endcsname{2.5}
\expandafter\def\csname pzoo@nemotron.16k.dpo.amc.sd\endcsname{0.00}
\expandafter\def\csname pzoo@nemotron.16k.dpo.gpqa\endcsname{23.4}
\expandafter\def\csname pzoo@nemotron.16k.dpo.gpqa.sd\endcsname{1.17}
\expandafter\def\csname pzoo@nemotron.16k.dpo.he\endcsname{5.3}
\expandafter\def\csname pzoo@nemotron.16k.dpo.he.sd\endcsname{0.35}
\expandafter\def\csname pzoo@nemotron.16k.dpo.ife\endcsname{43.3}
\expandafter\def\csname pzoo@nemotron.16k.dpo.ife.sd\endcsname{0.42}
\expandafter\def\csname pzoo@nemotron.16k.dpo.jee\endcsname{1.7}
\expandafter\def\csname pzoo@nemotron.16k.dpo.jee.sd\endcsname{0.37}
\expandafter\def\csname pzoo@nemotron.16k.dpo.lcb\endcsname{0.0}
\expandafter\def\csname pzoo@nemotron.16k.dpo.lcb.sd\endcsname{0.00}
\expandafter\def\csname pzoo@nemotron.16k.dpo.m500\endcsname{2.5}
\expandafter\def\csname pzoo@nemotron.16k.dpo.m500.sd\endcsname{0.12}
\expandafter\def\csname pzoo@nemotron.16k.dpo.mbpp\endcsname{5.3}
\expandafter\def\csname pzoo@nemotron.16k.dpo.mbpp.sd\endcsname{0.12}
\expandafter\def\csname pzoo@nemotron.16k.dpo.avg\endcsname{8.3}
\expandafter\def\csname pzoo@nemotron.16k.dpo.avg.sd\endcsname{0.06}
\expandafter\def\csname pzoo@nemotron.16k.dpo.gsm8k\endcsname{7.7}
\expandafter\def\csname pzoo@nemotron.16k.dpo.gsm8k.sd\endcsname{0.00}
\expandafter\def\csname pzoo@nemotron.16k.sft.a24\endcsname{0.0}
\expandafter\def\csname pzoo@nemotron.16k.sft.a24.sd\endcsname{0.00}
\expandafter\def\csname pzoo@nemotron.16k.sft.a25\endcsname{0.0}
\expandafter\def\csname pzoo@nemotron.16k.sft.a25.sd\endcsname{0.00}
\expandafter\def\csname pzoo@nemotron.16k.sft.amc\endcsname{0.0}
\expandafter\def\csname pzoo@nemotron.16k.sft.amc.sd\endcsname{0.00}
\expandafter\def\csname pzoo@nemotron.16k.sft.gpqa\endcsname{22.2}
\expandafter\def\csname pzoo@nemotron.16k.sft.gpqa.sd\endcsname{0.87}
\expandafter\def\csname pzoo@nemotron.16k.sft.he\endcsname{5.3}
\expandafter\def\csname pzoo@nemotron.16k.sft.he.sd\endcsname{0.35}
\expandafter\def\csname pzoo@nemotron.16k.sft.ife\endcsname{42.9}
\expandafter\def\csname pzoo@nemotron.16k.sft.ife.sd\endcsname{0.13}
\expandafter\def\csname pzoo@nemotron.16k.sft.jee\endcsname{1.2}
\expandafter\def\csname pzoo@nemotron.16k.sft.jee.sd\endcsname{0.08}
\expandafter\def\csname pzoo@nemotron.16k.sft.lcb\endcsname{0.0}
\expandafter\def\csname pzoo@nemotron.16k.sft.lcb.sd\endcsname{0.00}
\expandafter\def\csname pzoo@nemotron.16k.sft.m500\endcsname{2.9}
\expandafter\def\csname pzoo@nemotron.16k.sft.m500.sd\endcsname{0.31}
\expandafter\def\csname pzoo@nemotron.16k.sft.mbpp\endcsname{5.9}
\expandafter\def\csname pzoo@nemotron.16k.sft.mbpp.sd\endcsname{0.12}
\expandafter\def\csname pzoo@nemotron.16k.sft.avg\endcsname{8.1}
\expandafter\def\csname pzoo@nemotron.16k.sft.avg.sd\endcsname{0.11}
\expandafter\def\csname pzoo@nemotron.16k.sft.gsm8k\endcsname{8.6}
\expandafter\def\csname pzoo@nemotron.16k.sft.gsm8k.sd\endcsname{0.00}
\expandafter\def\csname pzoo@qwen25.4k.base.a24\endcsname{0.0}
\expandafter\def\csname pzoo@qwen25.4k.base.a24.sd\endcsname{0.00}
\expandafter\def\csname pzoo@qwen25.4k.base.a25\endcsname{0.0}
\expandafter\def\csname pzoo@qwen25.4k.base.a25.sd\endcsname{0.00}
\expandafter\def\csname pzoo@qwen25.4k.base.amc\endcsname{0.0}
\expandafter\def\csname pzoo@qwen25.4k.base.amc.sd\endcsname{0.00}
\expandafter\def\csname pzoo@qwen25.4k.base.gpqa\endcsname{11.1}
\expandafter\def\csname pzoo@qwen25.4k.base.gpqa.sd\endcsname{1.82}
\expandafter\def\csname pzoo@qwen25.4k.base.he\endcsname{5.7}
\expandafter\def\csname pzoo@qwen25.4k.base.he.sd\endcsname{0.70}
\expandafter\def\csname pzoo@qwen25.4k.base.ife\endcsname{29.9}
\expandafter\def\csname pzoo@qwen25.4k.base.ife.sd\endcsname{0.34}
\expandafter\def\csname pzoo@qwen25.4k.base.jee\endcsname{0.3}
\expandafter\def\csname pzoo@qwen25.4k.base.jee.sd\endcsname{0.10}
\expandafter\def\csname pzoo@qwen25.4k.base.lcb\endcsname{0.0}
\expandafter\def\csname pzoo@qwen25.4k.base.lcb.sd\endcsname{0.00}
\expandafter\def\csname pzoo@qwen25.4k.base.m500\endcsname{0.2}
\expandafter\def\csname pzoo@qwen25.4k.base.m500.sd\endcsname{0.35}
\expandafter\def\csname pzoo@qwen25.4k.base.mbpp\endcsname{0.1}
\expandafter\def\csname pzoo@qwen25.4k.base.mbpp.sd\endcsname{0.12}
\expandafter\def\csname pzoo@qwen25.4k.base.avg\endcsname{9.9}
\expandafter\def\csname pzoo@qwen25.4k.base.avg.sd\endcsname{0.15}
\expandafter\def\csname pzoo@qwen25.4k.base.gsm8k\endcsname{61.9}
\expandafter\def\csname pzoo@qwen25.4k.base.gsm8k.sd\endcsname{0.00}
\expandafter\def\csname pzoo@qwen25.4k.dpo.a24\endcsname{2.2}
\expandafter\def\csname pzoo@qwen25.4k.dpo.a24.sd\endcsname{1.92}
\expandafter\def\csname pzoo@qwen25.4k.dpo.a25\endcsname{0.0}
\expandafter\def\csname pzoo@qwen25.4k.dpo.a25.sd\endcsname{0.00}
\expandafter\def\csname pzoo@qwen25.4k.dpo.amc\endcsname{10.0}
\expandafter\def\csname pzoo@qwen25.4k.dpo.amc.sd\endcsname{2.50}
\expandafter\def\csname pzoo@qwen25.4k.dpo.gpqa\endcsname{27.9}
\expandafter\def\csname pzoo@qwen25.4k.dpo.gpqa.sd\endcsname{0.58}
\expandafter\def\csname pzoo@qwen25.4k.dpo.he\endcsname{55.7}
\expandafter\def\csname pzoo@qwen25.4k.dpo.he.sd\endcsname{0.70}
\expandafter\def\csname pzoo@qwen25.4k.dpo.ife\endcsname{58.6}
\expandafter\def\csname pzoo@qwen25.4k.dpo.ife.sd\endcsname{0.67}
\expandafter\def\csname pzoo@qwen25.4k.dpo.jee\endcsname{8.0}
\expandafter\def\csname pzoo@qwen25.4k.dpo.jee.sd\endcsname{0.64}
\expandafter\def\csname pzoo@qwen25.4k.dpo.lcb\endcsname{3.3}
\expandafter\def\csname pzoo@qwen25.4k.dpo.lcb.sd\endcsname{0.00}
\expandafter\def\csname pzoo@qwen25.4k.dpo.m500\endcsname{21.2}
\expandafter\def\csname pzoo@qwen25.4k.dpo.m500.sd\endcsname{1.00}
\expandafter\def\csname pzoo@qwen25.4k.dpo.mbpp\endcsname{44.5}
\expandafter\def\csname pzoo@qwen25.4k.dpo.mbpp.sd\endcsname{0.23}
\expandafter\def\csname pzoo@qwen25.4k.dpo.avg\endcsname{24.7}
\expandafter\def\csname pzoo@qwen25.4k.dpo.avg.sd\endcsname{0.44}
\expandafter\def\csname pzoo@qwen25.4k.dpo.gsm8k\endcsname{40.4}
\expandafter\def\csname pzoo@qwen25.4k.dpo.gsm8k.sd\endcsname{0.00}
\expandafter\def\csname pzoo@qwen25.4k.sft.a24\endcsname{3.3}
\expandafter\def\csname pzoo@qwen25.4k.sft.a24.sd\endcsname{0.00}
\expandafter\def\csname pzoo@qwen25.4k.sft.a25\endcsname{0.0}
\expandafter\def\csname pzoo@qwen25.4k.sft.a25.sd\endcsname{0.00}
\expandafter\def\csname pzoo@qwen25.4k.sft.amc\endcsname{8.3}
\expandafter\def\csname pzoo@qwen25.4k.sft.amc.sd\endcsname{1.44}
\expandafter\def\csname pzoo@qwen25.4k.sft.gpqa\endcsname{29.0}
\expandafter\def\csname pzoo@qwen25.4k.sft.gpqa.sd\endcsname{0.77}
\expandafter\def\csname pzoo@qwen25.4k.sft.he\endcsname{51.0}
\expandafter\def\csname pzoo@qwen25.4k.sft.he.sd\endcsname{0.35}
\expandafter\def\csname pzoo@qwen25.4k.sft.ife\endcsname{54.0}
\expandafter\def\csname pzoo@qwen25.4k.sft.ife.sd\endcsname{0.33}
\expandafter\def\csname pzoo@qwen25.4k.sft.jee\endcsname{6.1}
\expandafter\def\csname pzoo@qwen25.4k.sft.jee.sd\endcsname{0.54}
\expandafter\def\csname pzoo@qwen25.4k.sft.lcb\endcsname{3.6}
\expandafter\def\csname pzoo@qwen25.4k.sft.lcb.sd\endcsname{0.16}
\expandafter\def\csname pzoo@qwen25.4k.sft.m500\endcsname{18.8}
\expandafter\def\csname pzoo@qwen25.4k.sft.m500.sd\endcsname{0.69}
\expandafter\def\csname pzoo@qwen25.4k.sft.mbpp\endcsname{44.3}
\expandafter\def\csname pzoo@qwen25.4k.sft.mbpp.sd\endcsname{0.23}
\expandafter\def\csname pzoo@qwen25.4k.sft.avg\endcsname{23.4}
\expandafter\def\csname pzoo@qwen25.4k.sft.avg.sd\endcsname{0.08}
\expandafter\def\csname pzoo@qwen25.4k.sft.gsm8k\endcsname{39.0}
\expandafter\def\csname pzoo@qwen25.4k.sft.gsm8k.sd\endcsname{0.00}
\expandafter\def\csname pzoo@qwen3.4k.base.a24\endcsname{3.3}
\expandafter\def\csname pzoo@qwen3.4k.base.a24.sd\endcsname{0.00}
\expandafter\def\csname pzoo@qwen3.4k.base.a25\endcsname{2.2}
\expandafter\def\csname pzoo@qwen3.4k.base.a25.sd\endcsname{1.92}
\expandafter\def\csname pzoo@qwen3.4k.base.amc\endcsname{20.8}
\expandafter\def\csname pzoo@qwen3.4k.base.amc.sd\endcsname{3.82}
\expandafter\def\csname pzoo@qwen3.4k.base.gpqa\endcsname{25.1}
\expandafter\def\csname pzoo@qwen3.4k.base.gpqa.sd\endcsname{0.77}
\expandafter\def\csname pzoo@qwen3.4k.base.he\endcsname{64.2}
\expandafter\def\csname pzoo@qwen3.4k.base.he.sd\endcsname{0.93}
\expandafter\def\csname pzoo@qwen3.4k.base.ife\endcsname{36.4}
\expandafter\def\csname pzoo@qwen3.4k.base.ife.sd\endcsname{0.26}
\expandafter\def\csname pzoo@qwen3.4k.base.jee\endcsname{18.0}
\expandafter\def\csname pzoo@qwen3.4k.base.jee.sd\endcsname{0.76}
\expandafter\def\csname pzoo@qwen3.4k.base.lcb\endcsname{1.8}
\expandafter\def\csname pzoo@qwen3.4k.base.lcb.sd\endcsname{1.03}
\expandafter\def\csname pzoo@qwen3.4k.base.m500\endcsname{48.0}
\expandafter\def\csname pzoo@qwen3.4k.base.m500.sd\endcsname{0.35}
\expandafter\def\csname pzoo@qwen3.4k.base.mbpp\endcsname{46.5}
\expandafter\def\csname pzoo@qwen3.4k.base.mbpp.sd\endcsname{0.81}
\expandafter\def\csname pzoo@qwen3.4k.base.avg\endcsname{30.7}
\expandafter\def\csname pzoo@qwen3.4k.base.avg.sd\endcsname{0.28}
\expandafter\def\csname pzoo@qwen3.4k.base.gsm8k\endcsname{71.6}
\expandafter\def\csname pzoo@qwen3.4k.base.gsm8k.sd\endcsname{0.00}
\expandafter\def\csname pzoo@qwen3.4k.dpo.a24\endcsname{0.0}
\expandafter\def\csname pzoo@qwen3.4k.dpo.a24.sd\endcsname{0.00}
\expandafter\def\csname pzoo@qwen3.4k.dpo.a25\endcsname{0.0}
\expandafter\def\csname pzoo@qwen3.4k.dpo.a25.sd\endcsname{0.00}
\expandafter\def\csname pzoo@qwen3.4k.dpo.amc\endcsname{8.3}
\expandafter\def\csname pzoo@qwen3.4k.dpo.amc.sd\endcsname{1.44}
\expandafter\def\csname pzoo@qwen3.4k.dpo.gpqa\endcsname{31.3}
\expandafter\def\csname pzoo@qwen3.4k.dpo.gpqa.sd\endcsname{0.87}
\expandafter\def\csname pzoo@qwen3.4k.dpo.he\endcsname{67.7}
\expandafter\def\csname pzoo@qwen3.4k.dpo.he.sd\endcsname{0.61}
\expandafter\def\csname pzoo@qwen3.4k.dpo.ife\endcsname{64.9}
\expandafter\def\csname pzoo@qwen3.4k.dpo.ife.sd\endcsname{1.47}
\expandafter\def\csname pzoo@qwen3.4k.dpo.jee\endcsname{13.3}
\expandafter\def\csname pzoo@qwen3.4k.dpo.jee.sd\endcsname{1.25}
\expandafter\def\csname pzoo@qwen3.4k.dpo.lcb\endcsname{4.1}
\expandafter\def\csname pzoo@qwen3.4k.dpo.lcb.sd\endcsname{0.47}
\expandafter\def\csname pzoo@qwen3.4k.dpo.m500\endcsname{31.2}
\expandafter\def\csname pzoo@qwen3.4k.dpo.m500.sd\endcsname{1.06}
\expandafter\def\csname pzoo@qwen3.4k.dpo.mbpp\endcsname{54.7}
\expandafter\def\csname pzoo@qwen3.4k.dpo.mbpp.sd\endcsname{0.23}
\expandafter\def\csname pzoo@qwen3.4k.dpo.avg\endcsname{31.4}
\expandafter\def\csname pzoo@qwen3.4k.dpo.avg.sd\endcsname{0.23}
\expandafter\def\csname pzoo@qwen3.4k.dpo.gsm8k\endcsname{69.8}
\expandafter\def\csname pzoo@qwen3.4k.dpo.gsm8k.sd\endcsname{0.00}
\expandafter\def\csname pzoo@qwen3.4k.sft.a24\endcsname{0.0}
\expandafter\def\csname pzoo@qwen3.4k.sft.a24.sd\endcsname{0.00}
\expandafter\def\csname pzoo@qwen3.4k.sft.a25\endcsname{0.0}
\expandafter\def\csname pzoo@qwen3.4k.sft.a25.sd\endcsname{0.00}
\expandafter\def\csname pzoo@qwen3.4k.sft.amc\endcsname{16.7}
\expandafter\def\csname pzoo@qwen3.4k.sft.amc.sd\endcsname{2.89}
\expandafter\def\csname pzoo@qwen3.4k.sft.gpqa\endcsname{33.0}
\expandafter\def\csname pzoo@qwen3.4k.sft.gpqa.sd\endcsname{1.05}
\expandafter\def\csname pzoo@qwen3.4k.sft.he\endcsname{67.1}
\expandafter\def\csname pzoo@qwen3.4k.sft.he.sd\endcsname{0.61}
\expandafter\def\csname pzoo@qwen3.4k.sft.ife\endcsname{61.4}
\expandafter\def\csname pzoo@qwen3.4k.sft.ife.sd\endcsname{0.26}
\expandafter\def\csname pzoo@qwen3.4k.sft.jee\endcsname{11.9}
\expandafter\def\csname pzoo@qwen3.4k.sft.jee.sd\endcsname{0.54}
\expandafter\def\csname pzoo@qwen3.4k.sft.lcb\endcsname{4.4}
\expandafter\def\csname pzoo@qwen3.4k.sft.lcb.sd\endcsname{0.56}
\expandafter\def\csname pzoo@qwen3.4k.sft.m500\endcsname{28.2}
\expandafter\def\csname pzoo@qwen3.4k.sft.m500.sd\endcsname{0.35}
\expandafter\def\csname pzoo@qwen3.4k.sft.mbpp\endcsname{54.3}
\expandafter\def\csname pzoo@qwen3.4k.sft.mbpp.sd\endcsname{0.58}
\expandafter\def\csname pzoo@qwen3.4k.sft.avg\endcsname{31.5}
\expandafter\def\csname pzoo@qwen3.4k.sft.avg.sd\endcsname{0.33}
\expandafter\def\csname pzoo@qwen3.4k.sft.gsm8k\endcsname{69.4}
\expandafter\def\csname pzoo@qwen3.4k.sft.gsm8k.sd\endcsname{0.00}
\expandafter\def\csname pzoo@smollm2.4k.base.a24\endcsname{0.0}
\expandafter\def\csname pzoo@smollm2.4k.base.a24.sd\endcsname{0.00}
\expandafter\def\csname pzoo@smollm2.4k.base.a25\endcsname{0.0}
\expandafter\def\csname pzoo@smollm2.4k.base.a25.sd\endcsname{0.00}
\expandafter\def\csname pzoo@smollm2.4k.base.amc\endcsname{0.0}
\expandafter\def\csname pzoo@smollm2.4k.base.amc.sd\endcsname{0.00}
\expandafter\def\csname pzoo@smollm2.4k.base.gpqa\endcsname{15.7}
\expandafter\def\csname pzoo@smollm2.4k.base.gpqa.sd\endcsname{1.01}
\expandafter\def\csname pzoo@smollm2.4k.base.he\endcsname{0.0}
\expandafter\def\csname pzoo@smollm2.4k.base.he.sd\endcsname{0.00}
\expandafter\def\csname pzoo@smollm2.4k.base.ife\endcsname{31.5}
\expandafter\def\csname pzoo@smollm2.4k.base.ife.sd\endcsname{0.23}
\expandafter\def\csname pzoo@smollm2.4k.base.jee\endcsname{0.0}
\expandafter\def\csname pzoo@smollm2.4k.base.jee.sd\endcsname{0.00}
\expandafter\def\csname pzoo@smollm2.4k.base.lcb\endcsname{0.0}
\expandafter\def\csname pzoo@smollm2.4k.base.lcb.sd\endcsname{0.00}
\expandafter\def\csname pzoo@smollm2.4k.base.m500\endcsname{0.0}
\expandafter\def\csname pzoo@smollm2.4k.base.m500.sd\endcsname{0.00}
\expandafter\def\csname pzoo@smollm2.4k.base.mbpp\endcsname{1.9}
\expandafter\def\csname pzoo@smollm2.4k.base.mbpp.sd\endcsname{0.12}
\expandafter\def\csname pzoo@smollm2.4k.base.avg\endcsname{7.1}
\expandafter\def\csname pzoo@smollm2.4k.base.avg.sd\endcsname{0.08}
\expandafter\def\csname pzoo@smollm2.4k.base.gsm8k\endcsname{29.3}
\expandafter\def\csname pzoo@smollm2.4k.base.gsm8k.sd\endcsname{0.00}
\expandafter\def\csname pzoo@smollm2.4k.dpo.a24\endcsname{1.1}
\expandafter\def\csname pzoo@smollm2.4k.dpo.a24.sd\endcsname{1.92}
\expandafter\def\csname pzoo@smollm2.4k.dpo.a25\endcsname{0.0}
\expandafter\def\csname pzoo@smollm2.4k.dpo.a25.sd\endcsname{0.00}
\expandafter\def\csname pzoo@smollm2.4k.dpo.amc\endcsname{1.7}
\expandafter\def\csname pzoo@smollm2.4k.dpo.amc.sd\endcsname{1.44}
\expandafter\def\csname pzoo@smollm2.4k.dpo.gpqa\endcsname{25.8}
\expandafter\def\csname pzoo@smollm2.4k.dpo.gpqa.sd\endcsname{0.87}
\expandafter\def\csname pzoo@smollm2.4k.dpo.he\endcsname{30.9}
\expandafter\def\csname pzoo@smollm2.4k.dpo.he.sd\endcsname{1.76}
\expandafter\def\csname pzoo@smollm2.4k.dpo.ife\endcsname{50.4}
\expandafter\def\csname pzoo@smollm2.4k.dpo.ife.sd\endcsname{0.46}
\expandafter\def\csname pzoo@smollm2.4k.dpo.jee\endcsname{4.4}
\expandafter\def\csname pzoo@smollm2.4k.dpo.jee.sd\endcsname{0.30}
\expandafter\def\csname pzoo@smollm2.4k.dpo.lcb\endcsname{1.7}
\expandafter\def\csname pzoo@smollm2.4k.dpo.lcb.sd\endcsname{0.16}
\expandafter\def\csname pzoo@smollm2.4k.dpo.m500\endcsname{8.3}
\expandafter\def\csname pzoo@smollm2.4k.dpo.m500.sd\endcsname{0.46}
\expandafter\def\csname pzoo@smollm2.4k.dpo.mbpp\endcsname{37.7}
\expandafter\def\csname pzoo@smollm2.4k.dpo.mbpp.sd\endcsname{0.42}
\expandafter\def\csname pzoo@smollm2.4k.dpo.avg\endcsname{17.7}
\expandafter\def\csname pzoo@smollm2.4k.dpo.avg.sd\endcsname{0.19}
\expandafter\def\csname pzoo@smollm2.4k.dpo.gsm8k\endcsname{33.0}
\expandafter\def\csname pzoo@smollm2.4k.dpo.gsm8k.sd\endcsname{0.00}
\expandafter\def\csname pzoo@smollm2.4k.sft.a24\endcsname{0.0}
\expandafter\def\csname pzoo@smollm2.4k.sft.a24.sd\endcsname{0.00}
\expandafter\def\csname pzoo@smollm2.4k.sft.a25\endcsname{0.0}
\expandafter\def\csname pzoo@smollm2.4k.sft.a25.sd\endcsname{0.00}
\expandafter\def\csname pzoo@smollm2.4k.sft.amc\endcsname{2.5}
\expandafter\def\csname pzoo@smollm2.4k.sft.amc.sd\endcsname{2.50}
\expandafter\def\csname pzoo@smollm2.4k.sft.gpqa\endcsname{24.7}
\expandafter\def\csname pzoo@smollm2.4k.sft.gpqa.sd\endcsname{1.01}
\expandafter\def\csname pzoo@smollm2.4k.sft.he\endcsname{30.9}
\expandafter\def\csname pzoo@smollm2.4k.sft.he.sd\endcsname{0.70}
\expandafter\def\csname pzoo@smollm2.4k.sft.ife\endcsname{49.5}
\expandafter\def\csname pzoo@smollm2.4k.sft.ife.sd\endcsname{0.40}
\expandafter\def\csname pzoo@smollm2.4k.sft.jee\endcsname{3.7}
\expandafter\def\csname pzoo@smollm2.4k.sft.jee.sd\endcsname{0.37}
\expandafter\def\csname pzoo@smollm2.4k.sft.lcb\endcsname{1.6}
\expandafter\def\csname pzoo@smollm2.4k.sft.lcb.sd\endcsname{0.00}
\expandafter\def\csname pzoo@smollm2.4k.sft.m500\endcsname{6.3}
\expandafter\def\csname pzoo@smollm2.4k.sft.m500.sd\endcsname{0.12}
\expandafter\def\csname pzoo@smollm2.4k.sft.mbpp\endcsname{37.2}
\expandafter\def\csname pzoo@smollm2.4k.sft.mbpp.sd\endcsname{0.20}
\expandafter\def\csname pzoo@smollm2.4k.sft.avg\endcsname{17.2}
\expandafter\def\csname pzoo@smollm2.4k.sft.avg.sd\endcsname{0.34}
\expandafter\def\csname pzoo@smollm2.4k.sft.gsm8k\endcsname{33.3}
\expandafter\def\csname pzoo@smollm2.4k.sft.gsm8k.sd\endcsname{0.00}
\expandafter\def\csname pzoo@smollm2.16k.base.a24\endcsname{0.0}
\expandafter\def\csname pzoo@smollm2.16k.base.a24.sd\endcsname{0.00}
\expandafter\def\csname pzoo@smollm2.16k.base.a25\endcsname{0.0}
\expandafter\def\csname pzoo@smollm2.16k.base.a25.sd\endcsname{0.00}
\expandafter\def\csname pzoo@smollm2.16k.base.amc\endcsname{0.8}
\expandafter\def\csname pzoo@smollm2.16k.base.amc.sd\endcsname{1.44}
\expandafter\def\csname pzoo@smollm2.16k.base.gpqa\endcsname{24.6}
\expandafter\def\csname pzoo@smollm2.16k.base.gpqa.sd\endcsname{0.29}
\expandafter\def\csname pzoo@smollm2.16k.base.he\endcsname{24.0}
\expandafter\def\csname pzoo@smollm2.16k.base.he.sd\endcsname{0.35}
\expandafter\def\csname pzoo@smollm2.16k.base.ife\endcsname{47.4}
\expandafter\def\csname pzoo@smollm2.16k.base.ife.sd\endcsname{0.15}
\expandafter\def\csname pzoo@smollm2.16k.base.jee\endcsname{7.6}
\expandafter\def\csname pzoo@smollm2.16k.base.jee.sd\endcsname{0.39}
\expandafter\def\csname pzoo@smollm2.16k.base.lcb\endcsname{0.1}
\expandafter\def\csname pzoo@smollm2.16k.base.lcb.sd\endcsname{0.16}
\expandafter\def\csname pzoo@smollm2.16k.base.m500\endcsname{11.8}
\expandafter\def\csname pzoo@smollm2.16k.base.m500.sd\endcsname{0.92}
\expandafter\def\csname pzoo@smollm2.16k.base.mbpp\endcsname{36.5}
\expandafter\def\csname pzoo@smollm2.16k.base.mbpp.sd\endcsname{0.12}
\expandafter\def\csname pzoo@smollm2.16k.base.avg\endcsname{16.8}
\expandafter\def\csname pzoo@smollm2.16k.base.avg.sd\endcsname{0.06}
\expandafter\def\csname pzoo@smollm2.16k.base.gsm8k\endcsname{31.9}
\expandafter\def\csname pzoo@smollm2.16k.base.gsm8k.sd\endcsname{0.00}
\expandafter\def\csname pzoo@smollm2.16k.dpo.a24\endcsname{0.0}
\expandafter\def\csname pzoo@smollm2.16k.dpo.a24.sd\endcsname{0.00}
\expandafter\def\csname pzoo@smollm2.16k.dpo.a25\endcsname{0.0}
\expandafter\def\csname pzoo@smollm2.16k.dpo.a25.sd\endcsname{0.00}
\expandafter\def\csname pzoo@smollm2.16k.dpo.amc\endcsname{3.3}
\expandafter\def\csname pzoo@smollm2.16k.dpo.amc.sd\endcsname{1.44}
\expandafter\def\csname pzoo@smollm2.16k.dpo.gpqa\endcsname{26.3}
\expandafter\def\csname pzoo@smollm2.16k.dpo.gpqa.sd\endcsname{0.00}
\expandafter\def\csname pzoo@smollm2.16k.dpo.he\endcsname{32.3}
\expandafter\def\csname pzoo@smollm2.16k.dpo.he.sd\endcsname{1.06}
\expandafter\def\csname pzoo@smollm2.16k.dpo.ife\endcsname{54.9}
\expandafter\def\csname pzoo@smollm2.16k.dpo.ife.sd\endcsname{0.08}
\expandafter\def\csname pzoo@smollm2.16k.dpo.jee\endcsname{5.4}
\expandafter\def\csname pzoo@smollm2.16k.dpo.jee.sd\endcsname{0.69}
\expandafter\def\csname pzoo@smollm2.16k.dpo.lcb\endcsname{3.2}
\expandafter\def\csname pzoo@smollm2.16k.dpo.lcb.sd\endcsname{0.16}
\expandafter\def\csname pzoo@smollm2.16k.dpo.m500\endcsname{9.6}
\expandafter\def\csname pzoo@smollm2.16k.dpo.m500.sd\endcsname{0.53}
\expandafter\def\csname pzoo@smollm2.16k.dpo.mbpp\endcsname{36.9}
\expandafter\def\csname pzoo@smollm2.16k.dpo.mbpp.sd\endcsname{0.50}
\expandafter\def\csname pzoo@smollm2.16k.dpo.avg\endcsname{18.7}
\expandafter\def\csname pzoo@smollm2.16k.dpo.avg.sd\endcsname{0.18}
\expandafter\def\csname pzoo@smollm2.16k.dpo.gsm8k\endcsname{33.8}
\expandafter\def\csname pzoo@smollm2.16k.dpo.gsm8k.sd\endcsname{0.00}
\expandafter\def\csname pzoo@smollm2.16k.sft.a24\endcsname{0.0}
\expandafter\def\csname pzoo@smollm2.16k.sft.a24.sd\endcsname{0.00}
\expandafter\def\csname pzoo@smollm2.16k.sft.a25\endcsname{0.0}
\expandafter\def\csname pzoo@smollm2.16k.sft.a25.sd\endcsname{0.00}
\expandafter\def\csname pzoo@smollm2.16k.sft.amc\endcsname{1.7}
\expandafter\def\csname pzoo@smollm2.16k.sft.amc.sd\endcsname{1.44}
\expandafter\def\csname pzoo@smollm2.16k.sft.gpqa\endcsname{24.9}
\expandafter\def\csname pzoo@smollm2.16k.sft.gpqa.sd\endcsname{1.91}
\expandafter\def\csname pzoo@smollm2.16k.sft.he\endcsname{32.9}
\expandafter\def\csname pzoo@smollm2.16k.sft.he.sd\endcsname{0.61}
\expandafter\def\csname pzoo@smollm2.16k.sft.ife\endcsname{52.9}
\expandafter\def\csname pzoo@smollm2.16k.sft.ife.sd\endcsname{0.39}
\expandafter\def\csname pzoo@smollm2.16k.sft.jee\endcsname{4.7}
\expandafter\def\csname pzoo@smollm2.16k.sft.jee.sd\endcsname{0.72}
\expandafter\def\csname pzoo@smollm2.16k.sft.lcb\endcsname{3.1}
\expandafter\def\csname pzoo@smollm2.16k.sft.lcb.sd\endcsname{0.31}
\expandafter\def\csname pzoo@smollm2.16k.sft.m500\endcsname{9.6}
\expandafter\def\csname pzoo@smollm2.16k.sft.m500.sd\endcsname{0.20}
\expandafter\def\csname pzoo@smollm2.16k.sft.mbpp\endcsname{37.5}
\expandafter\def\csname pzoo@smollm2.16k.sft.mbpp.sd\endcsname{0.23}
\expandafter\def\csname pzoo@smollm2.16k.sft.avg\endcsname{18.2}
\expandafter\def\csname pzoo@smollm2.16k.sft.avg.sd\endcsname{0.03}
\expandafter\def\csname pzoo@smollm2.16k.sft.gsm8k\endcsname{32.8}
\expandafter\def\csname pzoo@smollm2.16k.sft.gsm8k.sd\endcsname{0.00}

\providecommand{\plang}[1]{\ifcsname plang@#1\endcsname\csname plang@#1\endcsname\else\textbf{??#1??}\fi}
\expandafter\def\csname plang@abl.noinst.base.arc-c\endcsname{32.1}
\expandafter\def\csname plang@abl.noinst.base.arc-e\endcsname{60.6}
\expandafter\def\csname plang@abl.noinst.base.boolq\endcsname{58.3}
\expandafter\def\csname plang@abl.noinst.base.csqa\endcsname{18.3}
\expandafter\def\csname plang@abl.noinst.base.copa\endcsname{66.0}
\expandafter\def\csname plang@abl.noinst.base.hellas\endcsname{45.7}
\expandafter\def\csname plang@abl.noinst.base.lambada\endcsname{45.6}
\expandafter\def\csname plang@abl.noinst.base.mmlu\endcsname{25.1}
\expandafter\def\csname plang@abl.noinst.base.obqa\endcsname{32.6}
\expandafter\def\csname plang@abl.noinst.base.piqa\endcsname{68.2}
\expandafter\def\csname plang@abl.noinst.base.winog\endcsname{54.6}
\expandafter\def\csname plang@abl.noinst.base.avg\endcsname{46.1}
\expandafter\def\csname plang@abl.noinst.sft.arc-c\endcsname{32.1}
\expandafter\def\csname plang@abl.noinst.sft.arc-e\endcsname{60.7}
\expandafter\def\csname plang@abl.noinst.sft.boolq\endcsname{57.2}
\expandafter\def\csname plang@abl.noinst.sft.csqa\endcsname{19.3}
\expandafter\def\csname plang@abl.noinst.sft.copa\endcsname{66.0}
\expandafter\def\csname plang@abl.noinst.sft.hellas\endcsname{46.5}
\expandafter\def\csname plang@abl.noinst.sft.lambada\endcsname{46.6}
\expandafter\def\csname plang@abl.noinst.sft.mmlu\endcsname{25.1}
\expandafter\def\csname plang@abl.noinst.sft.obqa\endcsname{32.8}
\expandafter\def\csname plang@abl.noinst.sft.piqa\endcsname{67.9}
\expandafter\def\csname plang@abl.noinst.sft.winog\endcsname{55.1}
\expandafter\def\csname plang@abl.noinst.sft.avg\endcsname{46.3}
\expandafter\def\csname plang@abl.noinst.dpo.arc-c\endcsname{32.3}
\expandafter\def\csname plang@abl.noinst.dpo.arc-e\endcsname{60.8}
\expandafter\def\csname plang@abl.noinst.dpo.boolq\endcsname{57.4}
\expandafter\def\csname plang@abl.noinst.dpo.csqa\endcsname{19.2}
\expandafter\def\csname plang@abl.noinst.dpo.copa\endcsname{66.0}
\expandafter\def\csname plang@abl.noinst.dpo.hellas\endcsname{46.5}
\expandafter\def\csname plang@abl.noinst.dpo.lambada\endcsname{46.6}
\expandafter\def\csname plang@abl.noinst.dpo.mmlu\endcsname{25.2}
\expandafter\def\csname plang@abl.noinst.dpo.obqa\endcsname{32.8}
\expandafter\def\csname plang@abl.noinst.dpo.piqa\endcsname{67.8}
\expandafter\def\csname plang@abl.noinst.dpo.winog\endcsname{55.1}
\expandafter\def\csname plang@abl.noinst.dpo.avg\endcsname{46.3}
\expandafter\def\csname plang@abl.noinst16k.base.arc-c\endcsname{32.7}
\expandafter\def\csname plang@abl.noinst16k.base.arc-e\endcsname{60.3}
\expandafter\def\csname plang@abl.noinst16k.base.boolq\endcsname{63.3}
\expandafter\def\csname plang@abl.noinst16k.base.csqa\endcsname{19.5}
\expandafter\def\csname plang@abl.noinst16k.base.copa\endcsname{69.0}
\expandafter\def\csname plang@abl.noinst16k.base.hellas\endcsname{45.6}
\expandafter\def\csname plang@abl.noinst16k.base.lambada\endcsname{47.0}
\expandafter\def\csname plang@abl.noinst16k.base.mmlu\endcsname{24.8}
\expandafter\def\csname plang@abl.noinst16k.base.obqa\endcsname{32.6}
\expandafter\def\csname plang@abl.noinst16k.base.piqa\endcsname{66.8}
\expandafter\def\csname plang@abl.noinst16k.base.winog\endcsname{54.7}
\expandafter\def\csname plang@abl.noinst16k.base.avg\endcsname{46.9}
\expandafter\def\csname plang@abl.noinst16k.sft.arc-c\endcsname{31.3}
\expandafter\def\csname plang@abl.noinst16k.sft.arc-e\endcsname{59.8}
\expandafter\def\csname plang@abl.noinst16k.sft.boolq\endcsname{60.7}
\expandafter\def\csname plang@abl.noinst16k.sft.csqa\endcsname{18.3}
\expandafter\def\csname plang@abl.noinst16k.sft.copa\endcsname{67.0}
\expandafter\def\csname plang@abl.noinst16k.sft.hellas\endcsname{46.3}
\expandafter\def\csname plang@abl.noinst16k.sft.lambada\endcsname{46.7}
\expandafter\def\csname plang@abl.noinst16k.sft.mmlu\endcsname{24.9}
\expandafter\def\csname plang@abl.noinst16k.sft.obqa\endcsname{32.8}
\expandafter\def\csname plang@abl.noinst16k.sft.piqa\endcsname{66.9}
\expandafter\def\csname plang@abl.noinst16k.sft.winog\endcsname{55.7}
\expandafter\def\csname plang@abl.noinst16k.sft.avg\endcsname{46.4}
\expandafter\def\csname plang@abl.noinst16k.dpo.arc-c\endcsname{31.3}
\expandafter\def\csname plang@abl.noinst16k.dpo.arc-e\endcsname{59.8}
\expandafter\def\csname plang@abl.noinst16k.dpo.boolq\endcsname{60.7}
\expandafter\def\csname plang@abl.noinst16k.dpo.csqa\endcsname{17.9}
\expandafter\def\csname plang@abl.noinst16k.dpo.copa\endcsname{67.0}
\expandafter\def\csname plang@abl.noinst16k.dpo.hellas\endcsname{46.5}
\expandafter\def\csname plang@abl.noinst16k.dpo.lambada\endcsname{46.9}
\expandafter\def\csname plang@abl.noinst16k.dpo.mmlu\endcsname{24.9}
\expandafter\def\csname plang@abl.noinst16k.dpo.obqa\endcsname{32.4}
\expandafter\def\csname plang@abl.noinst16k.dpo.piqa\endcsname{66.9}
\expandafter\def\csname plang@abl.noinst16k.dpo.winog\endcsname{55.9}
\expandafter\def\csname plang@abl.noinst16k.dpo.avg\endcsname{46.4}
\expandafter\def\csname plang@abl.noweb.base.arc-c\endcsname{34.5}
\expandafter\def\csname plang@abl.noweb.base.arc-e\endcsname{64.7}
\expandafter\def\csname plang@abl.noweb.base.boolq\endcsname{66.6}
\expandafter\def\csname plang@abl.noweb.base.csqa\endcsname{34.6}
\expandafter\def\csname plang@abl.noweb.base.copa\endcsname{67.0}
\expandafter\def\csname plang@abl.noweb.base.hellas\endcsname{46.2}
\expandafter\def\csname plang@abl.noweb.base.lambada\endcsname{38.7}
\expandafter\def\csname plang@abl.noweb.base.mmlu\endcsname{31.4}
\expandafter\def\csname plang@abl.noweb.base.obqa\endcsname{33.0}
\expandafter\def\csname plang@abl.noweb.base.piqa\endcsname{67.5}
\expandafter\def\csname plang@abl.noweb.base.winog\endcsname{56.0}
\expandafter\def\csname plang@abl.noweb.base.avg\endcsname{49.1}
\expandafter\def\csname plang@abl.noweb.sft.arc-c\endcsname{32.8}
\expandafter\def\csname plang@abl.noweb.sft.arc-e\endcsname{63.0}
\expandafter\def\csname plang@abl.noweb.sft.boolq\endcsname{64.8}
\expandafter\def\csname plang@abl.noweb.sft.csqa\endcsname{35.2}
\expandafter\def\csname plang@abl.noweb.sft.copa\endcsname{69.0}
\expandafter\def\csname plang@abl.noweb.sft.hellas\endcsname{46.7}
\expandafter\def\csname plang@abl.noweb.sft.lambada\endcsname{40.6}
\expandafter\def\csname plang@abl.noweb.sft.mmlu\endcsname{33.0}
\expandafter\def\csname plang@abl.noweb.sft.obqa\endcsname{31.8}
\expandafter\def\csname plang@abl.noweb.sft.piqa\endcsname{67.2}
\expandafter\def\csname plang@abl.noweb.sft.winog\endcsname{55.2}
\expandafter\def\csname plang@abl.noweb.sft.avg\endcsname{49.0}
\expandafter\def\csname plang@abl.noweb.dpo.arc-c\endcsname{32.8}
\expandafter\def\csname plang@abl.noweb.dpo.arc-e\endcsname{63.0}
\expandafter\def\csname plang@abl.noweb.dpo.boolq\endcsname{64.8}
\expandafter\def\csname plang@abl.noweb.dpo.csqa\endcsname{35.5}
\expandafter\def\csname plang@abl.noweb.dpo.copa\endcsname{69.0}
\expandafter\def\csname plang@abl.noweb.dpo.hellas\endcsname{46.8}
\expandafter\def\csname plang@abl.noweb.dpo.lambada\endcsname{40.7}
\expandafter\def\csname plang@abl.noweb.dpo.mmlu\endcsname{33.0}
\expandafter\def\csname plang@abl.noweb.dpo.obqa\endcsname{32.0}
\expandafter\def\csname plang@abl.noweb.dpo.piqa\endcsname{67.2}
\expandafter\def\csname plang@abl.noweb.dpo.winog\endcsname{55.0}
\expandafter\def\csname plang@abl.noweb.dpo.avg\endcsname{49.1}
\expandafter\def\csname plang@abl.noweb16k.base.arc-c\endcsname{35.6}
\expandafter\def\csname plang@abl.noweb16k.base.arc-e\endcsname{65.2}
\expandafter\def\csname plang@abl.noweb16k.base.boolq\endcsname{69.8}
\expandafter\def\csname plang@abl.noweb16k.base.csqa\endcsname{36.6}
\expandafter\def\csname plang@abl.noweb16k.base.copa\endcsname{70.0}
\expandafter\def\csname plang@abl.noweb16k.base.hellas\endcsname{45.4}
\expandafter\def\csname plang@abl.noweb16k.base.lambada\endcsname{40.5}
\expandafter\def\csname plang@abl.noweb16k.base.mmlu\endcsname{32.1}
\expandafter\def\csname plang@abl.noweb16k.base.obqa\endcsname{32.4}
\expandafter\def\csname plang@abl.noweb16k.base.piqa\endcsname{67.1}
\expandafter\def\csname plang@abl.noweb16k.base.winog\endcsname{55.8}
\expandafter\def\csname plang@abl.noweb16k.base.avg\endcsname{50.0}
\expandafter\def\csname plang@abl.noweb16k.sft.arc-c\endcsname{32.8}
\expandafter\def\csname plang@abl.noweb16k.sft.arc-e\endcsname{63.3}
\expandafter\def\csname plang@abl.noweb16k.sft.boolq\endcsname{66.4}
\expandafter\def\csname plang@abl.noweb16k.sft.csqa\endcsname{34.2}
\expandafter\def\csname plang@abl.noweb16k.sft.copa\endcsname{69.0}
\expandafter\def\csname plang@abl.noweb16k.sft.hellas\endcsname{46.4}
\expandafter\def\csname plang@abl.noweb16k.sft.lambada\endcsname{41.0}
\expandafter\def\csname plang@abl.noweb16k.sft.mmlu\endcsname{33.1}
\expandafter\def\csname plang@abl.noweb16k.sft.obqa\endcsname{32.8}
\expandafter\def\csname plang@abl.noweb16k.sft.piqa\endcsname{67.0}
\expandafter\def\csname plang@abl.noweb16k.sft.winog\endcsname{56.2}
\expandafter\def\csname plang@abl.noweb16k.sft.avg\endcsname{49.3}
\expandafter\def\csname plang@abl.noweb16k.dpo.arc-c\endcsname{32.9}
\expandafter\def\csname plang@abl.noweb16k.dpo.arc-e\endcsname{63.5}
\expandafter\def\csname plang@abl.noweb16k.dpo.boolq\endcsname{66.6}
\expandafter\def\csname plang@abl.noweb16k.dpo.csqa\endcsname{34.2}
\expandafter\def\csname plang@abl.noweb16k.dpo.copa\endcsname{69.0}
\expandafter\def\csname plang@abl.noweb16k.dpo.hellas\endcsname{46.5}
\expandafter\def\csname plang@abl.noweb16k.dpo.lambada\endcsname{41.2}
\expandafter\def\csname plang@abl.noweb16k.dpo.mmlu\endcsname{33.1}
\expandafter\def\csname plang@abl.noweb16k.dpo.obqa\endcsname{33.2}
\expandafter\def\csname plang@abl.noweb16k.dpo.piqa\endcsname{67.0}
\expandafter\def\csname plang@abl.noweb16k.dpo.winog\endcsname{56.4}
\expandafter\def\csname plang@abl.noweb16k.dpo.avg\endcsname{49.4}
\expandafter\def\csname plang@abl.mv100.base.arc-c\endcsname{34.4}
\expandafter\def\csname plang@abl.mv100.base.arc-e\endcsname{64.6}
\expandafter\def\csname plang@abl.mv100.base.boolq\endcsname{70.9}
\expandafter\def\csname plang@abl.mv100.base.csqa\endcsname{31.4}
\expandafter\def\csname plang@abl.mv100.base.copa\endcsname{67.0}
\expandafter\def\csname plang@abl.mv100.base.hellas\endcsname{48.5}
\expandafter\def\csname plang@abl.mv100.base.lambada\endcsname{43.8}
\expandafter\def\csname plang@abl.mv100.base.mmlu\endcsname{32.5}
\expandafter\def\csname plang@abl.mv100.base.obqa\endcsname{33.8}
\expandafter\def\csname plang@abl.mv100.base.piqa\endcsname{68.4}
\expandafter\def\csname plang@abl.mv100.base.winog\endcsname{57.7}
\expandafter\def\csname plang@abl.mv100.base.avg\endcsname{50.3}
\expandafter\def\csname plang@abl.mv100.sft.arc-c\endcsname{33.9}
\expandafter\def\csname plang@abl.mv100.sft.arc-e\endcsname{63.8}
\expandafter\def\csname plang@abl.mv100.sft.boolq\endcsname{70.5}
\expandafter\def\csname plang@abl.mv100.sft.csqa\endcsname{31.9}
\expandafter\def\csname plang@abl.mv100.sft.copa\endcsname{69.0}
\expandafter\def\csname plang@abl.mv100.sft.hellas\endcsname{49.3}
\expandafter\def\csname plang@abl.mv100.sft.lambada\endcsname{45.0}
\expandafter\def\csname plang@abl.mv100.sft.mmlu\endcsname{33.0}
\expandafter\def\csname plang@abl.mv100.sft.obqa\endcsname{33.6}
\expandafter\def\csname plang@abl.mv100.sft.piqa\endcsname{68.7}
\expandafter\def\csname plang@abl.mv100.sft.winog\endcsname{57.7}
\expandafter\def\csname plang@abl.mv100.sft.avg\endcsname{50.6}
\expandafter\def\csname plang@abl.mv100.dpo.arc-c\endcsname{33.9}
\expandafter\def\csname plang@abl.mv100.dpo.arc-e\endcsname{64.0}
\expandafter\def\csname plang@abl.mv100.dpo.boolq\endcsname{70.7}
\expandafter\def\csname plang@abl.mv100.dpo.csqa\endcsname{32.0}
\expandafter\def\csname plang@abl.mv100.dpo.copa\endcsname{70.0}
\expandafter\def\csname plang@abl.mv100.dpo.hellas\endcsname{49.4}
\expandafter\def\csname plang@abl.mv100.dpo.lambada\endcsname{45.0}
\expandafter\def\csname plang@abl.mv100.dpo.mmlu\endcsname{33.1}
\expandafter\def\csname plang@abl.mv100.dpo.obqa\endcsname{33.4}
\expandafter\def\csname plang@abl.mv100.dpo.piqa\endcsname{68.7}
\expandafter\def\csname plang@abl.mv100.dpo.winog\endcsname{57.5}
\expandafter\def\csname plang@abl.mv100.dpo.avg\endcsname{50.7}
\expandafter\def\csname plang@abl.mv100-16k.base.arc-c\endcsname{34.7}
\expandafter\def\csname plang@abl.mv100-16k.base.arc-e\endcsname{65.0}
\expandafter\def\csname plang@abl.mv100-16k.base.boolq\endcsname{67.7}
\expandafter\def\csname plang@abl.mv100-16k.base.csqa\endcsname{29.9}
\expandafter\def\csname plang@abl.mv100-16k.base.copa\endcsname{67.0}
\expandafter\def\csname plang@abl.mv100-16k.base.hellas\endcsname{47.1}
\expandafter\def\csname plang@abl.mv100-16k.base.lambada\endcsname{44.6}
\expandafter\def\csname plang@abl.mv100-16k.base.mmlu\endcsname{32.6}
\expandafter\def\csname plang@abl.mv100-16k.base.obqa\endcsname{32.8}
\expandafter\def\csname plang@abl.mv100-16k.base.piqa\endcsname{67.9}
\expandafter\def\csname plang@abl.mv100-16k.base.winog\endcsname{57.1}
\expandafter\def\csname plang@abl.mv100-16k.base.avg\endcsname{49.7}
\expandafter\def\csname plang@abl.mv100-16k.sft.arc-c\endcsname{33.4}
\expandafter\def\csname plang@abl.mv100-16k.sft.arc-e\endcsname{64.2}
\expandafter\def\csname plang@abl.mv100-16k.sft.boolq\endcsname{69.2}
\expandafter\def\csname plang@abl.mv100-16k.sft.csqa\endcsname{29.2}
\expandafter\def\csname plang@abl.mv100-16k.sft.copa\endcsname{68.0}
\expandafter\def\csname plang@abl.mv100-16k.sft.hellas\endcsname{48.8}
\expandafter\def\csname plang@abl.mv100-16k.sft.lambada\endcsname{45.0}
\expandafter\def\csname plang@abl.mv100-16k.sft.mmlu\endcsname{32.4}
\expandafter\def\csname plang@abl.mv100-16k.sft.obqa\endcsname{32.6}
\expandafter\def\csname plang@abl.mv100-16k.sft.piqa\endcsname{68.3}
\expandafter\def\csname plang@abl.mv100-16k.sft.winog\endcsname{58.7}
\expandafter\def\csname plang@abl.mv100-16k.sft.avg\endcsname{50.0}
\expandafter\def\csname plang@abl.mv100-16k.dpo.arc-c\endcsname{33.4}
\expandafter\def\csname plang@abl.mv100-16k.dpo.arc-e\endcsname{64.3}
\expandafter\def\csname plang@abl.mv100-16k.dpo.boolq\endcsname{69.4}
\expandafter\def\csname plang@abl.mv100-16k.dpo.csqa\endcsname{29.6}
\expandafter\def\csname plang@abl.mv100-16k.dpo.copa\endcsname{68.0}
\expandafter\def\csname plang@abl.mv100-16k.dpo.hellas\endcsname{49.0}
\expandafter\def\csname plang@abl.mv100-16k.dpo.lambada\endcsname{45.2}
\expandafter\def\csname plang@abl.mv100-16k.dpo.mmlu\endcsname{32.4}
\expandafter\def\csname plang@abl.mv100-16k.dpo.obqa\endcsname{32.8}
\expandafter\def\csname plang@abl.mv100-16k.dpo.piqa\endcsname{68.5}
\expandafter\def\csname plang@abl.mv100-16k.dpo.winog\endcsname{58.9}
\expandafter\def\csname plang@abl.mv100-16k.dpo.avg\endcsname{50.1}
\expandafter\def\csname plang@abl.noinst.arc-c.min\endcsname{32.1}
\expandafter\def\csname plang@abl.noinst.arc-c.max\endcsname{32.3}
\expandafter\def\csname plang@abl.noinst.arc-c.range\endcsname{32.1 to 32.3}
\expandafter\def\csname plang@abl.noinst.post.arc-c.min\endcsname{32.1}
\expandafter\def\csname plang@abl.noinst.post.arc-c.max\endcsname{32.3}
\expandafter\def\csname plang@abl.noinst.post.arc-c.range\endcsname{32.1 to 32.3}
\expandafter\def\csname plang@abl.noinst.arc-e.min\endcsname{60.6}
\expandafter\def\csname plang@abl.noinst.arc-e.max\endcsname{60.8}
\expandafter\def\csname plang@abl.noinst.arc-e.range\endcsname{60.6 to 60.8}
\expandafter\def\csname plang@abl.noinst.post.arc-e.min\endcsname{60.7}
\expandafter\def\csname plang@abl.noinst.post.arc-e.max\endcsname{60.8}
\expandafter\def\csname plang@abl.noinst.post.arc-e.range\endcsname{60.7 to 60.8}
\expandafter\def\csname plang@abl.noinst.boolq.min\endcsname{57.2}
\expandafter\def\csname plang@abl.noinst.boolq.max\endcsname{58.3}
\expandafter\def\csname plang@abl.noinst.boolq.range\endcsname{57.2 to 58.3}
\expandafter\def\csname plang@abl.noinst.post.boolq.min\endcsname{57.2}
\expandafter\def\csname plang@abl.noinst.post.boolq.max\endcsname{57.4}
\expandafter\def\csname plang@abl.noinst.post.boolq.range\endcsname{57.2 to 57.4}
\expandafter\def\csname plang@abl.noinst.csqa.min\endcsname{18.3}
\expandafter\def\csname plang@abl.noinst.csqa.max\endcsname{19.3}
\expandafter\def\csname plang@abl.noinst.csqa.range\endcsname{18.3 to 19.3}
\expandafter\def\csname plang@abl.noinst.post.csqa.min\endcsname{19.2}
\expandafter\def\csname plang@abl.noinst.post.csqa.max\endcsname{19.3}
\expandafter\def\csname plang@abl.noinst.post.csqa.range\endcsname{19.2 to 19.3}
\expandafter\def\csname plang@abl.noinst.copa.min\endcsname{66.0}
\expandafter\def\csname plang@abl.noinst.copa.max\endcsname{66.0}
\expandafter\def\csname plang@abl.noinst.copa.range\endcsname{66.0}
\expandafter\def\csname plang@abl.noinst.post.copa.min\endcsname{66.0}
\expandafter\def\csname plang@abl.noinst.post.copa.max\endcsname{66.0}
\expandafter\def\csname plang@abl.noinst.post.copa.range\endcsname{66.0}
\expandafter\def\csname plang@abl.noinst.hellas.min\endcsname{45.7}
\expandafter\def\csname plang@abl.noinst.hellas.max\endcsname{46.5}
\expandafter\def\csname plang@abl.noinst.hellas.range\endcsname{45.7 to 46.5}
\expandafter\def\csname plang@abl.noinst.post.hellas.min\endcsname{46.5}
\expandafter\def\csname plang@abl.noinst.post.hellas.max\endcsname{46.5}
\expandafter\def\csname plang@abl.noinst.post.hellas.range\endcsname{46.5}
\expandafter\def\csname plang@abl.noinst.lambada.min\endcsname{45.6}
\expandafter\def\csname plang@abl.noinst.lambada.max\endcsname{46.6}
\expandafter\def\csname plang@abl.noinst.lambada.range\endcsname{45.6 to 46.6}
\expandafter\def\csname plang@abl.noinst.post.lambada.min\endcsname{46.6}
\expandafter\def\csname plang@abl.noinst.post.lambada.max\endcsname{46.6}
\expandafter\def\csname plang@abl.noinst.post.lambada.range\endcsname{46.6}
\expandafter\def\csname plang@abl.noinst.mmlu.min\endcsname{25.1}
\expandafter\def\csname plang@abl.noinst.mmlu.max\endcsname{25.2}
\expandafter\def\csname plang@abl.noinst.mmlu.range\endcsname{25.1 to 25.2}
\expandafter\def\csname plang@abl.noinst.post.mmlu.min\endcsname{25.1}
\expandafter\def\csname plang@abl.noinst.post.mmlu.max\endcsname{25.2}
\expandafter\def\csname plang@abl.noinst.post.mmlu.range\endcsname{25.1 to 25.2}
\expandafter\def\csname plang@abl.noinst.obqa.min\endcsname{32.6}
\expandafter\def\csname plang@abl.noinst.obqa.max\endcsname{32.8}
\expandafter\def\csname plang@abl.noinst.obqa.range\endcsname{32.6 to 32.8}
\expandafter\def\csname plang@abl.noinst.post.obqa.min\endcsname{32.8}
\expandafter\def\csname plang@abl.noinst.post.obqa.max\endcsname{32.8}
\expandafter\def\csname plang@abl.noinst.post.obqa.range\endcsname{32.8}
\expandafter\def\csname plang@abl.noinst.piqa.min\endcsname{67.8}
\expandafter\def\csname plang@abl.noinst.piqa.max\endcsname{68.2}
\expandafter\def\csname plang@abl.noinst.piqa.range\endcsname{67.8 to 68.2}
\expandafter\def\csname plang@abl.noinst.post.piqa.min\endcsname{67.8}
\expandafter\def\csname plang@abl.noinst.post.piqa.max\endcsname{67.9}
\expandafter\def\csname plang@abl.noinst.post.piqa.range\endcsname{67.8 to 67.9}
\expandafter\def\csname plang@abl.noinst.winog.min\endcsname{54.6}
\expandafter\def\csname plang@abl.noinst.winog.max\endcsname{55.1}
\expandafter\def\csname plang@abl.noinst.winog.range\endcsname{54.6 to 55.1}
\expandafter\def\csname plang@abl.noinst.post.winog.min\endcsname{55.1}
\expandafter\def\csname plang@abl.noinst.post.winog.max\endcsname{55.1}
\expandafter\def\csname plang@abl.noinst.post.winog.range\endcsname{55.1}
\expandafter\def\csname plang@abl.noinst.avg.min\endcsname{46.1}
\expandafter\def\csname plang@abl.noinst.avg.max\endcsname{46.3}
\expandafter\def\csname plang@abl.noinst.avg.range\endcsname{46.1 to 46.3}
\expandafter\def\csname plang@abl.noinst.post.avg.min\endcsname{46.3}
\expandafter\def\csname plang@abl.noinst.post.avg.max\endcsname{46.3}
\expandafter\def\csname plang@abl.noinst.post.avg.range\endcsname{46.3}
\expandafter\def\csname plang@abl.noinst16k.arc-c.min\endcsname{31.3}
\expandafter\def\csname plang@abl.noinst16k.arc-c.max\endcsname{32.7}
\expandafter\def\csname plang@abl.noinst16k.arc-c.range\endcsname{31.3 to 32.7}
\expandafter\def\csname plang@abl.noinst16k.post.arc-c.min\endcsname{31.3}
\expandafter\def\csname plang@abl.noinst16k.post.arc-c.max\endcsname{31.3}
\expandafter\def\csname plang@abl.noinst16k.post.arc-c.range\endcsname{31.3}
\expandafter\def\csname plang@abl.noinst16k.arc-e.min\endcsname{59.8}
\expandafter\def\csname plang@abl.noinst16k.arc-e.max\endcsname{60.3}
\expandafter\def\csname plang@abl.noinst16k.arc-e.range\endcsname{59.8 to 60.3}
\expandafter\def\csname plang@abl.noinst16k.post.arc-e.min\endcsname{59.8}
\expandafter\def\csname plang@abl.noinst16k.post.arc-e.max\endcsname{59.8}
\expandafter\def\csname plang@abl.noinst16k.post.arc-e.range\endcsname{59.8}
\expandafter\def\csname plang@abl.noinst16k.boolq.min\endcsname{60.7}
\expandafter\def\csname plang@abl.noinst16k.boolq.max\endcsname{63.3}
\expandafter\def\csname plang@abl.noinst16k.boolq.range\endcsname{60.7 to 63.3}
\expandafter\def\csname plang@abl.noinst16k.post.boolq.min\endcsname{60.7}
\expandafter\def\csname plang@abl.noinst16k.post.boolq.max\endcsname{60.7}
\expandafter\def\csname plang@abl.noinst16k.post.boolq.range\endcsname{60.7}
\expandafter\def\csname plang@abl.noinst16k.csqa.min\endcsname{17.9}
\expandafter\def\csname plang@abl.noinst16k.csqa.max\endcsname{19.5}
\expandafter\def\csname plang@abl.noinst16k.csqa.range\endcsname{17.9 to 19.5}
\expandafter\def\csname plang@abl.noinst16k.post.csqa.min\endcsname{17.9}
\expandafter\def\csname plang@abl.noinst16k.post.csqa.max\endcsname{18.3}
\expandafter\def\csname plang@abl.noinst16k.post.csqa.range\endcsname{17.9 to 18.3}
\expandafter\def\csname plang@abl.noinst16k.copa.min\endcsname{67.0}
\expandafter\def\csname plang@abl.noinst16k.copa.max\endcsname{69.0}
\expandafter\def\csname plang@abl.noinst16k.copa.range\endcsname{67.0 to 69.0}
\expandafter\def\csname plang@abl.noinst16k.post.copa.min\endcsname{67.0}
\expandafter\def\csname plang@abl.noinst16k.post.copa.max\endcsname{67.0}
\expandafter\def\csname plang@abl.noinst16k.post.copa.range\endcsname{67.0}
\expandafter\def\csname plang@abl.noinst16k.hellas.min\endcsname{45.6}
\expandafter\def\csname plang@abl.noinst16k.hellas.max\endcsname{46.5}
\expandafter\def\csname plang@abl.noinst16k.hellas.range\endcsname{45.6 to 46.5}
\expandafter\def\csname plang@abl.noinst16k.post.hellas.min\endcsname{46.3}
\expandafter\def\csname plang@abl.noinst16k.post.hellas.max\endcsname{46.5}
\expandafter\def\csname plang@abl.noinst16k.post.hellas.range\endcsname{46.3 to 46.5}
\expandafter\def\csname plang@abl.noinst16k.lambada.min\endcsname{46.7}
\expandafter\def\csname plang@abl.noinst16k.lambada.max\endcsname{47.0}
\expandafter\def\csname plang@abl.noinst16k.lambada.range\endcsname{46.7 to 47.0}
\expandafter\def\csname plang@abl.noinst16k.post.lambada.min\endcsname{46.7}
\expandafter\def\csname plang@abl.noinst16k.post.lambada.max\endcsname{46.9}
\expandafter\def\csname plang@abl.noinst16k.post.lambada.range\endcsname{46.7 to 46.9}
\expandafter\def\csname plang@abl.noinst16k.mmlu.min\endcsname{24.8}
\expandafter\def\csname plang@abl.noinst16k.mmlu.max\endcsname{24.9}
\expandafter\def\csname plang@abl.noinst16k.mmlu.range\endcsname{24.8 to 24.9}
\expandafter\def\csname plang@abl.noinst16k.post.mmlu.min\endcsname{24.9}
\expandafter\def\csname plang@abl.noinst16k.post.mmlu.max\endcsname{24.9}
\expandafter\def\csname plang@abl.noinst16k.post.mmlu.range\endcsname{24.9}
\expandafter\def\csname plang@abl.noinst16k.obqa.min\endcsname{32.4}
\expandafter\def\csname plang@abl.noinst16k.obqa.max\endcsname{32.8}
\expandafter\def\csname plang@abl.noinst16k.obqa.range\endcsname{32.4 to 32.8}
\expandafter\def\csname plang@abl.noinst16k.post.obqa.min\endcsname{32.4}
\expandafter\def\csname plang@abl.noinst16k.post.obqa.max\endcsname{32.8}
\expandafter\def\csname plang@abl.noinst16k.post.obqa.range\endcsname{32.4 to 32.8}
\expandafter\def\csname plang@abl.noinst16k.piqa.min\endcsname{66.8}
\expandafter\def\csname plang@abl.noinst16k.piqa.max\endcsname{66.9}
\expandafter\def\csname plang@abl.noinst16k.piqa.range\endcsname{66.8 to 66.9}
\expandafter\def\csname plang@abl.noinst16k.post.piqa.min\endcsname{66.9}
\expandafter\def\csname plang@abl.noinst16k.post.piqa.max\endcsname{66.9}
\expandafter\def\csname plang@abl.noinst16k.post.piqa.range\endcsname{66.9}
\expandafter\def\csname plang@abl.noinst16k.winog.min\endcsname{54.7}
\expandafter\def\csname plang@abl.noinst16k.winog.max\endcsname{55.9}
\expandafter\def\csname plang@abl.noinst16k.winog.range\endcsname{54.7 to 55.9}
\expandafter\def\csname plang@abl.noinst16k.post.winog.min\endcsname{55.7}
\expandafter\def\csname plang@abl.noinst16k.post.winog.max\endcsname{55.9}
\expandafter\def\csname plang@abl.noinst16k.post.winog.range\endcsname{55.7 to 55.9}
\expandafter\def\csname plang@abl.noinst16k.avg.min\endcsname{46.4}
\expandafter\def\csname plang@abl.noinst16k.avg.max\endcsname{46.9}
\expandafter\def\csname plang@abl.noinst16k.avg.range\endcsname{46.4 to 46.9}
\expandafter\def\csname plang@abl.noinst16k.post.avg.min\endcsname{46.4}
\expandafter\def\csname plang@abl.noinst16k.post.avg.max\endcsname{46.4}
\expandafter\def\csname plang@abl.noinst16k.post.avg.range\endcsname{46.4}
\expandafter\def\csname plang@abl.noweb.arc-c.min\endcsname{32.8}
\expandafter\def\csname plang@abl.noweb.arc-c.max\endcsname{34.5}
\expandafter\def\csname plang@abl.noweb.arc-c.range\endcsname{32.8 to 34.5}
\expandafter\def\csname plang@abl.noweb.post.arc-c.min\endcsname{32.8}
\expandafter\def\csname plang@abl.noweb.post.arc-c.max\endcsname{32.8}
\expandafter\def\csname plang@abl.noweb.post.arc-c.range\endcsname{32.8}
\expandafter\def\csname plang@abl.noweb.arc-e.min\endcsname{63.0}
\expandafter\def\csname plang@abl.noweb.arc-e.max\endcsname{64.7}
\expandafter\def\csname plang@abl.noweb.arc-e.range\endcsname{63.0 to 64.7}
\expandafter\def\csname plang@abl.noweb.post.arc-e.min\endcsname{63.0}
\expandafter\def\csname plang@abl.noweb.post.arc-e.max\endcsname{63.0}
\expandafter\def\csname plang@abl.noweb.post.arc-e.range\endcsname{63.0}
\expandafter\def\csname plang@abl.noweb.boolq.min\endcsname{64.8}
\expandafter\def\csname plang@abl.noweb.boolq.max\endcsname{66.6}
\expandafter\def\csname plang@abl.noweb.boolq.range\endcsname{64.8 to 66.6}
\expandafter\def\csname plang@abl.noweb.post.boolq.min\endcsname{64.8}
\expandafter\def\csname plang@abl.noweb.post.boolq.max\endcsname{64.8}
\expandafter\def\csname plang@abl.noweb.post.boolq.range\endcsname{64.8}
\expandafter\def\csname plang@abl.noweb.csqa.min\endcsname{34.6}
\expandafter\def\csname plang@abl.noweb.csqa.max\endcsname{35.5}
\expandafter\def\csname plang@abl.noweb.csqa.range\endcsname{34.6 to 35.5}
\expandafter\def\csname plang@abl.noweb.post.csqa.min\endcsname{35.2}
\expandafter\def\csname plang@abl.noweb.post.csqa.max\endcsname{35.5}
\expandafter\def\csname plang@abl.noweb.post.csqa.range\endcsname{35.2 to 35.5}
\expandafter\def\csname plang@abl.noweb.copa.min\endcsname{67.0}
\expandafter\def\csname plang@abl.noweb.copa.max\endcsname{69.0}
\expandafter\def\csname plang@abl.noweb.copa.range\endcsname{67.0 to 69.0}
\expandafter\def\csname plang@abl.noweb.post.copa.min\endcsname{69.0}
\expandafter\def\csname plang@abl.noweb.post.copa.max\endcsname{69.0}
\expandafter\def\csname plang@abl.noweb.post.copa.range\endcsname{69.0}
\expandafter\def\csname plang@abl.noweb.hellas.min\endcsname{46.2}
\expandafter\def\csname plang@abl.noweb.hellas.max\endcsname{46.8}
\expandafter\def\csname plang@abl.noweb.hellas.range\endcsname{46.2 to 46.8}
\expandafter\def\csname plang@abl.noweb.post.hellas.min\endcsname{46.7}
\expandafter\def\csname plang@abl.noweb.post.hellas.max\endcsname{46.8}
\expandafter\def\csname plang@abl.noweb.post.hellas.range\endcsname{46.7 to 46.8}
\expandafter\def\csname plang@abl.noweb.lambada.min\endcsname{38.7}
\expandafter\def\csname plang@abl.noweb.lambada.max\endcsname{40.7}
\expandafter\def\csname plang@abl.noweb.lambada.range\endcsname{38.7 to 40.7}
\expandafter\def\csname plang@abl.noweb.post.lambada.min\endcsname{40.6}
\expandafter\def\csname plang@abl.noweb.post.lambada.max\endcsname{40.7}
\expandafter\def\csname plang@abl.noweb.post.lambada.range\endcsname{40.6 to 40.7}
\expandafter\def\csname plang@abl.noweb.mmlu.min\endcsname{31.4}
\expandafter\def\csname plang@abl.noweb.mmlu.max\endcsname{33.0}
\expandafter\def\csname plang@abl.noweb.mmlu.range\endcsname{31.4 to 33.0}
\expandafter\def\csname plang@abl.noweb.post.mmlu.min\endcsname{33.0}
\expandafter\def\csname plang@abl.noweb.post.mmlu.max\endcsname{33.0}
\expandafter\def\csname plang@abl.noweb.post.mmlu.range\endcsname{33.0}
\expandafter\def\csname plang@abl.noweb.obqa.min\endcsname{31.8}
\expandafter\def\csname plang@abl.noweb.obqa.max\endcsname{33.0}
\expandafter\def\csname plang@abl.noweb.obqa.range\endcsname{31.8 to 33.0}
\expandafter\def\csname plang@abl.noweb.post.obqa.min\endcsname{31.8}
\expandafter\def\csname plang@abl.noweb.post.obqa.max\endcsname{32.0}
\expandafter\def\csname plang@abl.noweb.post.obqa.range\endcsname{31.8 to 32.0}
\expandafter\def\csname plang@abl.noweb.piqa.min\endcsname{67.2}
\expandafter\def\csname plang@abl.noweb.piqa.max\endcsname{67.5}
\expandafter\def\csname plang@abl.noweb.piqa.range\endcsname{67.2 to 67.5}
\expandafter\def\csname plang@abl.noweb.post.piqa.min\endcsname{67.2}
\expandafter\def\csname plang@abl.noweb.post.piqa.max\endcsname{67.2}
\expandafter\def\csname plang@abl.noweb.post.piqa.range\endcsname{67.2}
\expandafter\def\csname plang@abl.noweb.winog.min\endcsname{55.0}
\expandafter\def\csname plang@abl.noweb.winog.max\endcsname{56.0}
\expandafter\def\csname plang@abl.noweb.winog.range\endcsname{55.0 to 56.0}
\expandafter\def\csname plang@abl.noweb.post.winog.min\endcsname{55.0}
\expandafter\def\csname plang@abl.noweb.post.winog.max\endcsname{55.2}
\expandafter\def\csname plang@abl.noweb.post.winog.range\endcsname{55.0 to 55.2}
\expandafter\def\csname plang@abl.noweb.avg.min\endcsname{49.0}
\expandafter\def\csname plang@abl.noweb.avg.max\endcsname{49.1}
\expandafter\def\csname plang@abl.noweb.avg.range\endcsname{49.0 to 49.1}
\expandafter\def\csname plang@abl.noweb.post.avg.min\endcsname{49.0}
\expandafter\def\csname plang@abl.noweb.post.avg.max\endcsname{49.1}
\expandafter\def\csname plang@abl.noweb.post.avg.range\endcsname{49.0 to 49.1}
\expandafter\def\csname plang@abl.noweb16k.arc-c.min\endcsname{32.8}
\expandafter\def\csname plang@abl.noweb16k.arc-c.max\endcsname{35.6}
\expandafter\def\csname plang@abl.noweb16k.arc-c.range\endcsname{32.8 to 35.6}
\expandafter\def\csname plang@abl.noweb16k.post.arc-c.min\endcsname{32.8}
\expandafter\def\csname plang@abl.noweb16k.post.arc-c.max\endcsname{32.9}
\expandafter\def\csname plang@abl.noweb16k.post.arc-c.range\endcsname{32.8 to 32.9}
\expandafter\def\csname plang@abl.noweb16k.arc-e.min\endcsname{63.3}
\expandafter\def\csname plang@abl.noweb16k.arc-e.max\endcsname{65.2}
\expandafter\def\csname plang@abl.noweb16k.arc-e.range\endcsname{63.3 to 65.2}
\expandafter\def\csname plang@abl.noweb16k.post.arc-e.min\endcsname{63.3}
\expandafter\def\csname plang@abl.noweb16k.post.arc-e.max\endcsname{63.5}
\expandafter\def\csname plang@abl.noweb16k.post.arc-e.range\endcsname{63.3 to 63.5}
\expandafter\def\csname plang@abl.noweb16k.boolq.min\endcsname{66.4}
\expandafter\def\csname plang@abl.noweb16k.boolq.max\endcsname{69.8}
\expandafter\def\csname plang@abl.noweb16k.boolq.range\endcsname{66.4 to 69.8}
\expandafter\def\csname plang@abl.noweb16k.post.boolq.min\endcsname{66.4}
\expandafter\def\csname plang@abl.noweb16k.post.boolq.max\endcsname{66.6}
\expandafter\def\csname plang@abl.noweb16k.post.boolq.range\endcsname{66.4 to 66.6}
\expandafter\def\csname plang@abl.noweb16k.csqa.min\endcsname{34.2}
\expandafter\def\csname plang@abl.noweb16k.csqa.max\endcsname{36.6}
\expandafter\def\csname plang@abl.noweb16k.csqa.range\endcsname{34.2 to 36.6}
\expandafter\def\csname plang@abl.noweb16k.post.csqa.min\endcsname{34.2}
\expandafter\def\csname plang@abl.noweb16k.post.csqa.max\endcsname{34.2}
\expandafter\def\csname plang@abl.noweb16k.post.csqa.range\endcsname{34.2}
\expandafter\def\csname plang@abl.noweb16k.copa.min\endcsname{69.0}
\expandafter\def\csname plang@abl.noweb16k.copa.max\endcsname{70.0}
\expandafter\def\csname plang@abl.noweb16k.copa.range\endcsname{69.0 to 70.0}
\expandafter\def\csname plang@abl.noweb16k.post.copa.min\endcsname{69.0}
\expandafter\def\csname plang@abl.noweb16k.post.copa.max\endcsname{69.0}
\expandafter\def\csname plang@abl.noweb16k.post.copa.range\endcsname{69.0}
\expandafter\def\csname plang@abl.noweb16k.hellas.min\endcsname{45.4}
\expandafter\def\csname plang@abl.noweb16k.hellas.max\endcsname{46.5}
\expandafter\def\csname plang@abl.noweb16k.hellas.range\endcsname{45.4 to 46.5}
\expandafter\def\csname plang@abl.noweb16k.post.hellas.min\endcsname{46.4}
\expandafter\def\csname plang@abl.noweb16k.post.hellas.max\endcsname{46.5}
\expandafter\def\csname plang@abl.noweb16k.post.hellas.range\endcsname{46.4 to 46.5}
\expandafter\def\csname plang@abl.noweb16k.lambada.min\endcsname{40.5}
\expandafter\def\csname plang@abl.noweb16k.lambada.max\endcsname{41.2}
\expandafter\def\csname plang@abl.noweb16k.lambada.range\endcsname{40.5 to 41.2}
\expandafter\def\csname plang@abl.noweb16k.post.lambada.min\endcsname{41.0}
\expandafter\def\csname plang@abl.noweb16k.post.lambada.max\endcsname{41.2}
\expandafter\def\csname plang@abl.noweb16k.post.lambada.range\endcsname{41.0 to 41.2}
\expandafter\def\csname plang@abl.noweb16k.mmlu.min\endcsname{32.1}
\expandafter\def\csname plang@abl.noweb16k.mmlu.max\endcsname{33.1}
\expandafter\def\csname plang@abl.noweb16k.mmlu.range\endcsname{32.1 to 33.1}
\expandafter\def\csname plang@abl.noweb16k.post.mmlu.min\endcsname{33.1}
\expandafter\def\csname plang@abl.noweb16k.post.mmlu.max\endcsname{33.1}
\expandafter\def\csname plang@abl.noweb16k.post.mmlu.range\endcsname{33.1}
\expandafter\def\csname plang@abl.noweb16k.obqa.min\endcsname{32.4}
\expandafter\def\csname plang@abl.noweb16k.obqa.max\endcsname{33.2}
\expandafter\def\csname plang@abl.noweb16k.obqa.range\endcsname{32.4 to 33.2}
\expandafter\def\csname plang@abl.noweb16k.post.obqa.min\endcsname{32.8}
\expandafter\def\csname plang@abl.noweb16k.post.obqa.max\endcsname{33.2}
\expandafter\def\csname plang@abl.noweb16k.post.obqa.range\endcsname{32.8 to 33.2}
\expandafter\def\csname plang@abl.noweb16k.piqa.min\endcsname{67.0}
\expandafter\def\csname plang@abl.noweb16k.piqa.max\endcsname{67.1}
\expandafter\def\csname plang@abl.noweb16k.piqa.range\endcsname{67.0 to 67.1}
\expandafter\def\csname plang@abl.noweb16k.post.piqa.min\endcsname{67.0}
\expandafter\def\csname plang@abl.noweb16k.post.piqa.max\endcsname{67.0}
\expandafter\def\csname plang@abl.noweb16k.post.piqa.range\endcsname{67.0}
\expandafter\def\csname plang@abl.noweb16k.winog.min\endcsname{55.8}
\expandafter\def\csname plang@abl.noweb16k.winog.max\endcsname{56.4}
\expandafter\def\csname plang@abl.noweb16k.winog.range\endcsname{55.8 to 56.4}
\expandafter\def\csname plang@abl.noweb16k.post.winog.min\endcsname{56.2}
\expandafter\def\csname plang@abl.noweb16k.post.winog.max\endcsname{56.4}
\expandafter\def\csname plang@abl.noweb16k.post.winog.range\endcsname{56.2 to 56.4}
\expandafter\def\csname plang@abl.noweb16k.avg.min\endcsname{49.3}
\expandafter\def\csname plang@abl.noweb16k.avg.max\endcsname{50.0}
\expandafter\def\csname plang@abl.noweb16k.avg.range\endcsname{49.3 to 50.0}
\expandafter\def\csname plang@abl.noweb16k.post.avg.min\endcsname{49.3}
\expandafter\def\csname plang@abl.noweb16k.post.avg.max\endcsname{49.4}
\expandafter\def\csname plang@abl.noweb16k.post.avg.range\endcsname{49.3 to 49.4}
\expandafter\def\csname plang@abl.mv100.arc-c.min\endcsname{33.9}
\expandafter\def\csname plang@abl.mv100.arc-c.max\endcsname{34.4}
\expandafter\def\csname plang@abl.mv100.arc-c.range\endcsname{33.9 to 34.4}
\expandafter\def\csname plang@abl.mv100.post.arc-c.min\endcsname{33.9}
\expandafter\def\csname plang@abl.mv100.post.arc-c.max\endcsname{33.9}
\expandafter\def\csname plang@abl.mv100.post.arc-c.range\endcsname{33.9}
\expandafter\def\csname plang@abl.mv100.arc-e.min\endcsname{63.8}
\expandafter\def\csname plang@abl.mv100.arc-e.max\endcsname{64.6}
\expandafter\def\csname plang@abl.mv100.arc-e.range\endcsname{63.8 to 64.6}
\expandafter\def\csname plang@abl.mv100.post.arc-e.min\endcsname{63.8}
\expandafter\def\csname plang@abl.mv100.post.arc-e.max\endcsname{64.0}
\expandafter\def\csname plang@abl.mv100.post.arc-e.range\endcsname{63.8 to 64.0}
\expandafter\def\csname plang@abl.mv100.boolq.min\endcsname{70.5}
\expandafter\def\csname plang@abl.mv100.boolq.max\endcsname{70.9}
\expandafter\def\csname plang@abl.mv100.boolq.range\endcsname{70.5 to 70.9}
\expandafter\def\csname plang@abl.mv100.post.boolq.min\endcsname{70.5}
\expandafter\def\csname plang@abl.mv100.post.boolq.max\endcsname{70.7}
\expandafter\def\csname plang@abl.mv100.post.boolq.range\endcsname{70.5 to 70.7}
\expandafter\def\csname plang@abl.mv100.csqa.min\endcsname{31.4}
\expandafter\def\csname plang@abl.mv100.csqa.max\endcsname{32.0}
\expandafter\def\csname plang@abl.mv100.csqa.range\endcsname{31.4 to 32.0}
\expandafter\def\csname plang@abl.mv100.post.csqa.min\endcsname{31.9}
\expandafter\def\csname plang@abl.mv100.post.csqa.max\endcsname{32.0}
\expandafter\def\csname plang@abl.mv100.post.csqa.range\endcsname{31.9 to 32.0}
\expandafter\def\csname plang@abl.mv100.copa.min\endcsname{67.0}
\expandafter\def\csname plang@abl.mv100.copa.max\endcsname{70.0}
\expandafter\def\csname plang@abl.mv100.copa.range\endcsname{67.0 to 70.0}
\expandafter\def\csname plang@abl.mv100.post.copa.min\endcsname{69.0}
\expandafter\def\csname plang@abl.mv100.post.copa.max\endcsname{70.0}
\expandafter\def\csname plang@abl.mv100.post.copa.range\endcsname{69.0 to 70.0}
\expandafter\def\csname plang@abl.mv100.hellas.min\endcsname{48.5}
\expandafter\def\csname plang@abl.mv100.hellas.max\endcsname{49.4}
\expandafter\def\csname plang@abl.mv100.hellas.range\endcsname{48.5 to 49.4}
\expandafter\def\csname plang@abl.mv100.post.hellas.min\endcsname{49.3}
\expandafter\def\csname plang@abl.mv100.post.hellas.max\endcsname{49.4}
\expandafter\def\csname plang@abl.mv100.post.hellas.range\endcsname{49.3 to 49.4}
\expandafter\def\csname plang@abl.mv100.lambada.min\endcsname{43.8}
\expandafter\def\csname plang@abl.mv100.lambada.max\endcsname{45.0}
\expandafter\def\csname plang@abl.mv100.lambada.range\endcsname{43.8 to 45.0}
\expandafter\def\csname plang@abl.mv100.post.lambada.min\endcsname{45.0}
\expandafter\def\csname plang@abl.mv100.post.lambada.max\endcsname{45.0}
\expandafter\def\csname plang@abl.mv100.post.lambada.range\endcsname{45.0}
\expandafter\def\csname plang@abl.mv100.mmlu.min\endcsname{32.5}
\expandafter\def\csname plang@abl.mv100.mmlu.max\endcsname{33.1}
\expandafter\def\csname plang@abl.mv100.mmlu.range\endcsname{32.5 to 33.1}
\expandafter\def\csname plang@abl.mv100.post.mmlu.min\endcsname{33.0}
\expandafter\def\csname plang@abl.mv100.post.mmlu.max\endcsname{33.1}
\expandafter\def\csname plang@abl.mv100.post.mmlu.range\endcsname{33.0 to 33.1}
\expandafter\def\csname plang@abl.mv100.obqa.min\endcsname{33.4}
\expandafter\def\csname plang@abl.mv100.obqa.max\endcsname{33.8}
\expandafter\def\csname plang@abl.mv100.obqa.range\endcsname{33.4 to 33.8}
\expandafter\def\csname plang@abl.mv100.post.obqa.min\endcsname{33.4}
\expandafter\def\csname plang@abl.mv100.post.obqa.max\endcsname{33.6}
\expandafter\def\csname plang@abl.mv100.post.obqa.range\endcsname{33.4 to 33.6}
\expandafter\def\csname plang@abl.mv100.piqa.min\endcsname{68.4}
\expandafter\def\csname plang@abl.mv100.piqa.max\endcsname{68.7}
\expandafter\def\csname plang@abl.mv100.piqa.range\endcsname{68.4 to 68.7}
\expandafter\def\csname plang@abl.mv100.post.piqa.min\endcsname{68.7}
\expandafter\def\csname plang@abl.mv100.post.piqa.max\endcsname{68.7}
\expandafter\def\csname plang@abl.mv100.post.piqa.range\endcsname{68.7}
\expandafter\def\csname plang@abl.mv100.winog.min\endcsname{57.5}
\expandafter\def\csname plang@abl.mv100.winog.max\endcsname{57.7}
\expandafter\def\csname plang@abl.mv100.winog.range\endcsname{57.5 to 57.7}
\expandafter\def\csname plang@abl.mv100.post.winog.min\endcsname{57.5}
\expandafter\def\csname plang@abl.mv100.post.winog.max\endcsname{57.7}
\expandafter\def\csname plang@abl.mv100.post.winog.range\endcsname{57.5 to 57.7}
\expandafter\def\csname plang@abl.mv100.avg.min\endcsname{50.3}
\expandafter\def\csname plang@abl.mv100.avg.max\endcsname{50.7}
\expandafter\def\csname plang@abl.mv100.avg.range\endcsname{50.3 to 50.7}
\expandafter\def\csname plang@abl.mv100.post.avg.min\endcsname{50.6}
\expandafter\def\csname plang@abl.mv100.post.avg.max\endcsname{50.7}
\expandafter\def\csname plang@abl.mv100.post.avg.range\endcsname{50.6 to 50.7}
\expandafter\def\csname plang@abl.mv100-16k.arc-c.min\endcsname{33.4}
\expandafter\def\csname plang@abl.mv100-16k.arc-c.max\endcsname{34.7}
\expandafter\def\csname plang@abl.mv100-16k.arc-c.range\endcsname{33.4 to 34.7}
\expandafter\def\csname plang@abl.mv100-16k.post.arc-c.min\endcsname{33.4}
\expandafter\def\csname plang@abl.mv100-16k.post.arc-c.max\endcsname{33.4}
\expandafter\def\csname plang@abl.mv100-16k.post.arc-c.range\endcsname{33.4}
\expandafter\def\csname plang@abl.mv100-16k.arc-e.min\endcsname{64.2}
\expandafter\def\csname plang@abl.mv100-16k.arc-e.max\endcsname{65.0}
\expandafter\def\csname plang@abl.mv100-16k.arc-e.range\endcsname{64.2 to 65.0}
\expandafter\def\csname plang@abl.mv100-16k.post.arc-e.min\endcsname{64.2}
\expandafter\def\csname plang@abl.mv100-16k.post.arc-e.max\endcsname{64.3}
\expandafter\def\csname plang@abl.mv100-16k.post.arc-e.range\endcsname{64.2 to 64.3}
\expandafter\def\csname plang@abl.mv100-16k.boolq.min\endcsname{67.7}
\expandafter\def\csname plang@abl.mv100-16k.boolq.max\endcsname{69.4}
\expandafter\def\csname plang@abl.mv100-16k.boolq.range\endcsname{67.7 to 69.4}
\expandafter\def\csname plang@abl.mv100-16k.post.boolq.min\endcsname{69.2}
\expandafter\def\csname plang@abl.mv100-16k.post.boolq.max\endcsname{69.4}
\expandafter\def\csname plang@abl.mv100-16k.post.boolq.range\endcsname{69.2 to 69.4}
\expandafter\def\csname plang@abl.mv100-16k.csqa.min\endcsname{29.2}
\expandafter\def\csname plang@abl.mv100-16k.csqa.max\endcsname{29.9}
\expandafter\def\csname plang@abl.mv100-16k.csqa.range\endcsname{29.2 to 29.9}
\expandafter\def\csname plang@abl.mv100-16k.post.csqa.min\endcsname{29.2}
\expandafter\def\csname plang@abl.mv100-16k.post.csqa.max\endcsname{29.6}
\expandafter\def\csname plang@abl.mv100-16k.post.csqa.range\endcsname{29.2 to 29.6}
\expandafter\def\csname plang@abl.mv100-16k.copa.min\endcsname{67.0}
\expandafter\def\csname plang@abl.mv100-16k.copa.max\endcsname{68.0}
\expandafter\def\csname plang@abl.mv100-16k.copa.range\endcsname{67.0 to 68.0}
\expandafter\def\csname plang@abl.mv100-16k.post.copa.min\endcsname{68.0}
\expandafter\def\csname plang@abl.mv100-16k.post.copa.max\endcsname{68.0}
\expandafter\def\csname plang@abl.mv100-16k.post.copa.range\endcsname{68.0}
\expandafter\def\csname plang@abl.mv100-16k.hellas.min\endcsname{47.1}
\expandafter\def\csname plang@abl.mv100-16k.hellas.max\endcsname{49.0}
\expandafter\def\csname plang@abl.mv100-16k.hellas.range\endcsname{47.1 to 49.0}
\expandafter\def\csname plang@abl.mv100-16k.post.hellas.min\endcsname{48.8}
\expandafter\def\csname plang@abl.mv100-16k.post.hellas.max\endcsname{49.0}
\expandafter\def\csname plang@abl.mv100-16k.post.hellas.range\endcsname{48.8 to 49.0}
\expandafter\def\csname plang@abl.mv100-16k.lambada.min\endcsname{44.6}
\expandafter\def\csname plang@abl.mv100-16k.lambada.max\endcsname{45.2}
\expandafter\def\csname plang@abl.mv100-16k.lambada.range\endcsname{44.6 to 45.2}
\expandafter\def\csname plang@abl.mv100-16k.post.lambada.min\endcsname{45.0}
\expandafter\def\csname plang@abl.mv100-16k.post.lambada.max\endcsname{45.2}
\expandafter\def\csname plang@abl.mv100-16k.post.lambada.range\endcsname{45.0 to 45.2}
\expandafter\def\csname plang@abl.mv100-16k.mmlu.min\endcsname{32.4}
\expandafter\def\csname plang@abl.mv100-16k.mmlu.max\endcsname{32.6}
\expandafter\def\csname plang@abl.mv100-16k.mmlu.range\endcsname{32.4 to 32.6}
\expandafter\def\csname plang@abl.mv100-16k.post.mmlu.min\endcsname{32.4}
\expandafter\def\csname plang@abl.mv100-16k.post.mmlu.max\endcsname{32.4}
\expandafter\def\csname plang@abl.mv100-16k.post.mmlu.range\endcsname{32.4}
\expandafter\def\csname plang@abl.mv100-16k.obqa.min\endcsname{32.6}
\expandafter\def\csname plang@abl.mv100-16k.obqa.max\endcsname{32.8}
\expandafter\def\csname plang@abl.mv100-16k.obqa.range\endcsname{32.6 to 32.8}
\expandafter\def\csname plang@abl.mv100-16k.post.obqa.min\endcsname{32.6}
\expandafter\def\csname plang@abl.mv100-16k.post.obqa.max\endcsname{32.8}
\expandafter\def\csname plang@abl.mv100-16k.post.obqa.range\endcsname{32.6 to 32.8}
\expandafter\def\csname plang@abl.mv100-16k.piqa.min\endcsname{67.9}
\expandafter\def\csname plang@abl.mv100-16k.piqa.max\endcsname{68.5}
\expandafter\def\csname plang@abl.mv100-16k.piqa.range\endcsname{67.9 to 68.5}
\expandafter\def\csname plang@abl.mv100-16k.post.piqa.min\endcsname{68.3}
\expandafter\def\csname plang@abl.mv100-16k.post.piqa.max\endcsname{68.5}
\expandafter\def\csname plang@abl.mv100-16k.post.piqa.range\endcsname{68.3 to 68.5}
\expandafter\def\csname plang@abl.mv100-16k.winog.min\endcsname{57.1}
\expandafter\def\csname plang@abl.mv100-16k.winog.max\endcsname{58.9}
\expandafter\def\csname plang@abl.mv100-16k.winog.range\endcsname{57.1 to 58.9}
\expandafter\def\csname plang@abl.mv100-16k.post.winog.min\endcsname{58.7}
\expandafter\def\csname plang@abl.mv100-16k.post.winog.max\endcsname{58.9}
\expandafter\def\csname plang@abl.mv100-16k.post.winog.range\endcsname{58.7 to 58.9}
\expandafter\def\csname plang@abl.mv100-16k.avg.min\endcsname{49.7}
\expandafter\def\csname plang@abl.mv100-16k.avg.max\endcsname{50.1}
\expandafter\def\csname plang@abl.mv100-16k.avg.range\endcsname{49.7 to 50.1}
\expandafter\def\csname plang@abl.mv100-16k.post.avg.min\endcsname{50.0}
\expandafter\def\csname plang@abl.mv100-16k.post.avg.max\endcsname{50.1}
\expandafter\def\csname plang@abl.mv100-16k.post.avg.range\endcsname{50.0 to 50.1}
\expandafter\def\csname plang@abl.noinst.all.arc-c.min\endcsname{31.3}
\expandafter\def\csname plang@abl.noinst.all.arc-c.max\endcsname{32.7}
\expandafter\def\csname plang@abl.noinst.all.arc-c.range\endcsname{31.3 to 32.7}
\expandafter\def\csname plang@abl.noinst.all.arc-e.min\endcsname{59.8}
\expandafter\def\csname plang@abl.noinst.all.arc-e.max\endcsname{60.8}
\expandafter\def\csname plang@abl.noinst.all.arc-e.range\endcsname{59.8 to 60.8}
\expandafter\def\csname plang@abl.noinst.all.boolq.min\endcsname{57.2}
\expandafter\def\csname plang@abl.noinst.all.boolq.max\endcsname{63.3}
\expandafter\def\csname plang@abl.noinst.all.boolq.range\endcsname{57.2 to 63.3}
\expandafter\def\csname plang@abl.noinst.all.csqa.min\endcsname{17.9}
\expandafter\def\csname plang@abl.noinst.all.csqa.max\endcsname{19.5}
\expandafter\def\csname plang@abl.noinst.all.csqa.range\endcsname{17.9 to 19.5}
\expandafter\def\csname plang@abl.noinst.all.copa.min\endcsname{66.0}
\expandafter\def\csname plang@abl.noinst.all.copa.max\endcsname{69.0}
\expandafter\def\csname plang@abl.noinst.all.copa.range\endcsname{66.0 to 69.0}
\expandafter\def\csname plang@abl.noinst.all.hellas.min\endcsname{45.6}
\expandafter\def\csname plang@abl.noinst.all.hellas.max\endcsname{46.5}
\expandafter\def\csname plang@abl.noinst.all.hellas.range\endcsname{45.6 to 46.5}
\expandafter\def\csname plang@abl.noinst.all.lambada.min\endcsname{45.6}
\expandafter\def\csname plang@abl.noinst.all.lambada.max\endcsname{47.0}
\expandafter\def\csname plang@abl.noinst.all.lambada.range\endcsname{45.6 to 47.0}
\expandafter\def\csname plang@abl.noinst.all.mmlu.min\endcsname{24.8}
\expandafter\def\csname plang@abl.noinst.all.mmlu.max\endcsname{25.2}
\expandafter\def\csname plang@abl.noinst.all.mmlu.range\endcsname{24.8 to 25.2}
\expandafter\def\csname plang@abl.noinst.all.obqa.min\endcsname{32.4}
\expandafter\def\csname plang@abl.noinst.all.obqa.max\endcsname{32.8}
\expandafter\def\csname plang@abl.noinst.all.obqa.range\endcsname{32.4 to 32.8}
\expandafter\def\csname plang@abl.noinst.all.piqa.min\endcsname{66.8}
\expandafter\def\csname plang@abl.noinst.all.piqa.max\endcsname{68.2}
\expandafter\def\csname plang@abl.noinst.all.piqa.range\endcsname{66.8 to 68.2}
\expandafter\def\csname plang@abl.noinst.all.winog.min\endcsname{54.6}
\expandafter\def\csname plang@abl.noinst.all.winog.max\endcsname{55.9}
\expandafter\def\csname plang@abl.noinst.all.winog.range\endcsname{54.6 to 55.9}
\expandafter\def\csname plang@abl.noinst.all.avg.min\endcsname{46.1}
\expandafter\def\csname plang@abl.noinst.all.avg.max\endcsname{46.9}
\expandafter\def\csname plang@abl.noinst.all.avg.range\endcsname{46.1 to 46.9}
\expandafter\def\csname plang@abl.noweb.all.arc-c.min\endcsname{32.8}
\expandafter\def\csname plang@abl.noweb.all.arc-c.max\endcsname{35.6}
\expandafter\def\csname plang@abl.noweb.all.arc-c.range\endcsname{32.8 to 35.6}
\expandafter\def\csname plang@abl.noweb.all.arc-e.min\endcsname{63.0}
\expandafter\def\csname plang@abl.noweb.all.arc-e.max\endcsname{65.2}
\expandafter\def\csname plang@abl.noweb.all.arc-e.range\endcsname{63.0 to 65.2}
\expandafter\def\csname plang@abl.noweb.all.boolq.min\endcsname{64.8}
\expandafter\def\csname plang@abl.noweb.all.boolq.max\endcsname{69.8}
\expandafter\def\csname plang@abl.noweb.all.boolq.range\endcsname{64.8 to 69.8}
\expandafter\def\csname plang@abl.noweb.all.csqa.min\endcsname{34.2}
\expandafter\def\csname plang@abl.noweb.all.csqa.max\endcsname{36.6}
\expandafter\def\csname plang@abl.noweb.all.csqa.range\endcsname{34.2 to 36.6}
\expandafter\def\csname plang@abl.noweb.all.copa.min\endcsname{67.0}
\expandafter\def\csname plang@abl.noweb.all.copa.max\endcsname{70.0}
\expandafter\def\csname plang@abl.noweb.all.copa.range\endcsname{67.0 to 70.0}
\expandafter\def\csname plang@abl.noweb.all.hellas.min\endcsname{45.4}
\expandafter\def\csname plang@abl.noweb.all.hellas.max\endcsname{46.8}
\expandafter\def\csname plang@abl.noweb.all.hellas.range\endcsname{45.4 to 46.8}
\expandafter\def\csname plang@abl.noweb.all.lambada.min\endcsname{38.7}
\expandafter\def\csname plang@abl.noweb.all.lambada.max\endcsname{41.2}
\expandafter\def\csname plang@abl.noweb.all.lambada.range\endcsname{38.7 to 41.2}
\expandafter\def\csname plang@abl.noweb.all.mmlu.min\endcsname{31.4}
\expandafter\def\csname plang@abl.noweb.all.mmlu.max\endcsname{33.1}
\expandafter\def\csname plang@abl.noweb.all.mmlu.range\endcsname{31.4 to 33.1}
\expandafter\def\csname plang@abl.noweb.all.obqa.min\endcsname{31.8}
\expandafter\def\csname plang@abl.noweb.all.obqa.max\endcsname{33.2}
\expandafter\def\csname plang@abl.noweb.all.obqa.range\endcsname{31.8 to 33.2}
\expandafter\def\csname plang@abl.noweb.all.piqa.min\endcsname{67.0}
\expandafter\def\csname plang@abl.noweb.all.piqa.max\endcsname{67.5}
\expandafter\def\csname plang@abl.noweb.all.piqa.range\endcsname{67.0 to 67.5}
\expandafter\def\csname plang@abl.noweb.all.winog.min\endcsname{55.0}
\expandafter\def\csname plang@abl.noweb.all.winog.max\endcsname{56.4}
\expandafter\def\csname plang@abl.noweb.all.winog.range\endcsname{55.0 to 56.4}
\expandafter\def\csname plang@abl.noweb.all.avg.min\endcsname{49.0}
\expandafter\def\csname plang@abl.noweb.all.avg.max\endcsname{50.0}
\expandafter\def\csname plang@abl.noweb.all.avg.range\endcsname{49.0 to 50.0}
\expandafter\def\csname plang@abl.mv100.all.arc-c.min\endcsname{33.4}
\expandafter\def\csname plang@abl.mv100.all.arc-c.max\endcsname{34.7}
\expandafter\def\csname plang@abl.mv100.all.arc-c.range\endcsname{33.4 to 34.7}
\expandafter\def\csname plang@abl.mv100.all.arc-e.min\endcsname{63.8}
\expandafter\def\csname plang@abl.mv100.all.arc-e.max\endcsname{65.0}
\expandafter\def\csname plang@abl.mv100.all.arc-e.range\endcsname{63.8 to 65.0}
\expandafter\def\csname plang@abl.mv100.all.boolq.min\endcsname{67.7}
\expandafter\def\csname plang@abl.mv100.all.boolq.max\endcsname{70.9}
\expandafter\def\csname plang@abl.mv100.all.boolq.range\endcsname{67.7 to 70.9}
\expandafter\def\csname plang@abl.mv100.all.csqa.min\endcsname{29.2}
\expandafter\def\csname plang@abl.mv100.all.csqa.max\endcsname{32.0}
\expandafter\def\csname plang@abl.mv100.all.csqa.range\endcsname{29.2 to 32.0}
\expandafter\def\csname plang@abl.mv100.all.copa.min\endcsname{67.0}
\expandafter\def\csname plang@abl.mv100.all.copa.max\endcsname{70.0}
\expandafter\def\csname plang@abl.mv100.all.copa.range\endcsname{67.0 to 70.0}
\expandafter\def\csname plang@abl.mv100.all.hellas.min\endcsname{47.1}
\expandafter\def\csname plang@abl.mv100.all.hellas.max\endcsname{49.4}
\expandafter\def\csname plang@abl.mv100.all.hellas.range\endcsname{47.1 to 49.4}
\expandafter\def\csname plang@abl.mv100.all.lambada.min\endcsname{43.8}
\expandafter\def\csname plang@abl.mv100.all.lambada.max\endcsname{45.2}
\expandafter\def\csname plang@abl.mv100.all.lambada.range\endcsname{43.8 to 45.2}
\expandafter\def\csname plang@abl.mv100.all.mmlu.min\endcsname{32.4}
\expandafter\def\csname plang@abl.mv100.all.mmlu.max\endcsname{33.1}
\expandafter\def\csname plang@abl.mv100.all.mmlu.range\endcsname{32.4 to 33.1}
\expandafter\def\csname plang@abl.mv100.all.obqa.min\endcsname{32.6}
\expandafter\def\csname plang@abl.mv100.all.obqa.max\endcsname{33.8}
\expandafter\def\csname plang@abl.mv100.all.obqa.range\endcsname{32.6 to 33.8}
\expandafter\def\csname plang@abl.mv100.all.piqa.min\endcsname{67.9}
\expandafter\def\csname plang@abl.mv100.all.piqa.max\endcsname{68.7}
\expandafter\def\csname plang@abl.mv100.all.piqa.range\endcsname{67.9 to 68.7}
\expandafter\def\csname plang@abl.mv100.all.winog.min\endcsname{57.1}
\expandafter\def\csname plang@abl.mv100.all.winog.max\endcsname{58.9}
\expandafter\def\csname plang@abl.mv100.all.winog.range\endcsname{57.1 to 58.9}
\expandafter\def\csname plang@abl.mv100.all.avg.min\endcsname{49.7}
\expandafter\def\csname plang@abl.mv100.all.avg.max\endcsname{50.7}
\expandafter\def\csname plang@abl.mv100.all.avg.range\endcsname{49.7 to 50.7}
\expandafter\def\csname plang@abl.noinst-gap.arc-c.min\endcsname{1.6}
\expandafter\def\csname plang@abl.noinst-gap.arc-c.max\endcsname{2.3}
\expandafter\def\csname plang@abl.noinst-gap.arc-c.range\endcsname{1.6 to 2.3}
\expandafter\def\csname plang@abl.noinst-gap.arc-e.min\endcsname{3.1}
\expandafter\def\csname plang@abl.noinst-gap.arc-e.max\endcsname{4.7}
\expandafter\def\csname plang@abl.noinst-gap.arc-e.range\endcsname{3.1 to 4.7}
\expandafter\def\csname plang@abl.noinst-gap.boolq.min\endcsname{4.4}
\expandafter\def\csname plang@abl.noinst-gap.boolq.max\endcsname{13.3}
\expandafter\def\csname plang@abl.noinst-gap.boolq.range\endcsname{4.4 to 13.3}
\expandafter\def\csname plang@abl.noinst-gap.csqa.min\endcsname{10.4}
\expandafter\def\csname plang@abl.noinst-gap.csqa.max\endcsname{13.1}
\expandafter\def\csname plang@abl.noinst-gap.csqa.range\endcsname{10.4 to 13.1}
\expandafter\def\csname plang@abl.noinst-gap.copa.min\endcsname{\ensuremath{-2.0}}
\expandafter\def\csname plang@abl.noinst-gap.copa.max\endcsname{4.0}
\expandafter\def\csname plang@abl.noinst-gap.copa.range\endcsname{\ensuremath{-2.0} to 4.0}
\expandafter\def\csname plang@abl.noinst-gap.hellas.min\endcsname{1.5}
\expandafter\def\csname plang@abl.noinst-gap.hellas.max\endcsname{2.9}
\expandafter\def\csname plang@abl.noinst-gap.hellas.range\endcsname{1.5 to 2.9}
\expandafter\def\csname plang@abl.noinst-gap.lambada.min\endcsname{\ensuremath{-2.3}}
\expandafter\def\csname plang@abl.noinst-gap.lambada.max\endcsname{\ensuremath{-1.6}}
\expandafter\def\csname plang@abl.noinst-gap.lambada.range\endcsname{\ensuremath{-2.3} to \ensuremath{-1.6}}
\expandafter\def\csname plang@abl.noinst-gap.mmlu.min\endcsname{7.4}
\expandafter\def\csname plang@abl.noinst-gap.mmlu.max\endcsname{7.9}
\expandafter\def\csname plang@abl.noinst-gap.mmlu.range\endcsname{7.4 to 7.9}
\expandafter\def\csname plang@abl.noinst-gap.obqa.min\endcsname{\ensuremath{-0.2}}
\expandafter\def\csname plang@abl.noinst-gap.obqa.max\endcsname{1.2}
\expandafter\def\csname plang@abl.noinst-gap.obqa.range\endcsname{\ensuremath{-0.2} to 1.2}
\expandafter\def\csname plang@abl.noinst-gap.piqa.min\endcsname{0.3}
\expandafter\def\csname plang@abl.noinst-gap.piqa.max\endcsname{1.6}
\expandafter\def\csname plang@abl.noinst-gap.piqa.range\endcsname{0.3 to 1.6}
\expandafter\def\csname plang@abl.noinst-gap.winog.min\endcsname{2.4}
\expandafter\def\csname plang@abl.noinst-gap.winog.max\endcsname{3.1}
\expandafter\def\csname plang@abl.noinst-gap.winog.range\endcsname{2.4 to 3.1}
\expandafter\def\csname plang@abl.noinst-gap.avg.min\endcsname{2.8}
\expandafter\def\csname plang@abl.noinst-gap.avg.max\endcsname{4.4}
\expandafter\def\csname plang@abl.noinst-gap.avg.range\endcsname{2.8 to 4.4}
\expandafter\def\csname plang@abl.noweb-gap.arc-c.min\endcsname{\ensuremath{-0.9}}
\expandafter\def\csname plang@abl.noweb-gap.arc-c.max\endcsname{1.1}
\expandafter\def\csname plang@abl.noweb-gap.arc-c.range\endcsname{\ensuremath{-0.9} to 1.1}
\expandafter\def\csname plang@abl.noweb-gap.arc-e.min\endcsname{\ensuremath{-0.2}}
\expandafter\def\csname plang@abl.noweb-gap.arc-e.max\endcsname{1.0}
\expandafter\def\csname plang@abl.noweb-gap.arc-e.range\endcsname{\ensuremath{-0.2} to 1.0}
\expandafter\def\csname plang@abl.noweb-gap.boolq.min\endcsname{\ensuremath{-2.0}}
\expandafter\def\csname plang@abl.noweb-gap.boolq.max\endcsname{5.8}
\expandafter\def\csname plang@abl.noweb-gap.boolq.range\endcsname{\ensuremath{-2.0} to 5.8}
\expandafter\def\csname plang@abl.noweb-gap.csqa.min\endcsname{\ensuremath{-6.7}}
\expandafter\def\csname plang@abl.noweb-gap.csqa.max\endcsname{\ensuremath{-3.1}}
\expandafter\def\csname plang@abl.noweb-gap.csqa.range\endcsname{\ensuremath{-6.7} to \ensuremath{-3.1}}
\expandafter\def\csname plang@abl.noweb-gap.copa.min\endcsname{\ensuremath{-3.0}}
\expandafter\def\csname plang@abl.noweb-gap.copa.max\endcsname{1.0}
\expandafter\def\csname plang@abl.noweb-gap.copa.range\endcsname{\ensuremath{-3.0} to 1.0}
\expandafter\def\csname plang@abl.noweb-gap.hellas.min\endcsname{1.8}
\expandafter\def\csname plang@abl.noweb-gap.hellas.max\endcsname{2.6}
\expandafter\def\csname plang@abl.noweb-gap.hellas.range\endcsname{1.8 to 2.6}
\expandafter\def\csname plang@abl.noweb-gap.lambada.min\endcsname{3.9}
\expandafter\def\csname plang@abl.noweb-gap.lambada.max\endcsname{5.1}
\expandafter\def\csname plang@abl.noweb-gap.lambada.range\endcsname{3.9 to 5.1}
\expandafter\def\csname plang@abl.noweb-gap.mmlu.min\endcsname{\ensuremath{-0.7}}
\expandafter\def\csname plang@abl.noweb-gap.mmlu.max\endcsname{1.0}
\expandafter\def\csname plang@abl.noweb-gap.mmlu.range\endcsname{\ensuremath{-0.7} to 1.0}
\expandafter\def\csname plang@abl.noweb-gap.obqa.min\endcsname{\ensuremath{-0.4}}
\expandafter\def\csname plang@abl.noweb-gap.obqa.max\endcsname{1.8}
\expandafter\def\csname plang@abl.noweb-gap.obqa.range\endcsname{\ensuremath{-0.4} to 1.8}
\expandafter\def\csname plang@abl.noweb-gap.piqa.min\endcsname{0.8}
\expandafter\def\csname plang@abl.noweb-gap.piqa.max\endcsname{1.5}
\expandafter\def\csname plang@abl.noweb-gap.piqa.range\endcsname{0.8 to 1.5}
\expandafter\def\csname plang@abl.noweb-gap.winog.min\endcsname{1.3}
\expandafter\def\csname plang@abl.noweb-gap.winog.max\endcsname{2.5}
\expandafter\def\csname plang@abl.noweb-gap.winog.range\endcsname{1.3 to 2.5}
\expandafter\def\csname plang@abl.noweb-gap.avg.min\endcsname{\ensuremath{-0.4}}
\expandafter\def\csname plang@abl.noweb-gap.avg.max\endcsname{1.6}
\expandafter\def\csname plang@abl.noweb-gap.avg.range\endcsname{\ensuremath{-0.4} to 1.6}
\expandafter\def\csname plang@main.comma.base.arc-c\endcsname{36.2}
\expandafter\def\csname plang@main.comma.base.arc-e\endcsname{63.1}
\expandafter\def\csname plang@main.comma.base.boolq\endcsname{63.2}
\expandafter\def\csname plang@main.comma.base.csqa\endcsname{20.4}
\expandafter\def\csname plang@main.comma.base.copa\endcsname{70.0}
\expandafter\def\csname plang@main.comma.base.hellas\endcsname{53.5}
\expandafter\def\csname plang@main.comma.base.lambada\endcsname{54.5}
\expandafter\def\csname plang@main.comma.base.mmlu\endcsname{26.5}
\expandafter\def\csname plang@main.comma.base.obqa\endcsname{32.6}
\expandafter\def\csname plang@main.comma.base.piqa\endcsname{71.2}
\expandafter\def\csname plang@main.comma.base.winog\endcsname{59.3}
\expandafter\def\csname plang@main.comma.base.avg\endcsname{50.0}
\expandafter\def\csname plang@main.comma.sft.arc-c\endcsname{36.5}
\expandafter\def\csname plang@main.comma.sft.arc-e\endcsname{64.6}
\expandafter\def\csname plang@main.comma.sft.boolq\endcsname{64.1}
\expandafter\def\csname plang@main.comma.sft.csqa\endcsname{20.3}
\expandafter\def\csname plang@main.comma.sft.copa\endcsname{74.0}
\expandafter\def\csname plang@main.comma.sft.hellas\endcsname{54.0}
\expandafter\def\csname plang@main.comma.sft.lambada\endcsname{57.0}
\expandafter\def\csname plang@main.comma.sft.mmlu\endcsname{27.2}
\expandafter\def\csname plang@main.comma.sft.obqa\endcsname{33.2}
\expandafter\def\csname plang@main.comma.sft.piqa\endcsname{71.9}
\expandafter\def\csname plang@main.comma.sft.winog\endcsname{60.9}
\expandafter\def\csname plang@main.comma.sft.avg\endcsname{51.3}
\expandafter\def\csname plang@main.comma.dpo.arc-c\endcsname{36.7}
\expandafter\def\csname plang@main.comma.dpo.arc-e\endcsname{64.7}
\expandafter\def\csname plang@main.comma.dpo.boolq\endcsname{64.7}
\expandafter\def\csname plang@main.comma.dpo.csqa\endcsname{20.5}
\expandafter\def\csname plang@main.comma.dpo.copa\endcsname{74.0}
\expandafter\def\csname plang@main.comma.dpo.hellas\endcsname{54.2}
\expandafter\def\csname plang@main.comma.dpo.lambada\endcsname{57.3}
\expandafter\def\csname plang@main.comma.dpo.mmlu\endcsname{27.2}
\expandafter\def\csname plang@main.comma.dpo.obqa\endcsname{33.2}
\expandafter\def\csname plang@main.comma.dpo.piqa\endcsname{71.9}
\expandafter\def\csname plang@main.comma.dpo.winog\endcsname{60.9}
\expandafter\def\csname plang@main.comma.dpo.avg\endcsname{51.4}
\expandafter\def\csname plang@main.mv.base.arc-c\endcsname{40.3}
\expandafter\def\csname plang@main.mv.base.arc-e\endcsname{70.9}
\expandafter\def\csname plang@main.mv.base.boolq\endcsname{73.5}
\expandafter\def\csname plang@main.mv.base.csqa\endcsname{51.4}
\expandafter\def\csname plang@main.mv.base.copa\endcsname{71.0}
\expandafter\def\csname plang@main.mv.base.hellas\endcsname{54.5}
\expandafter\def\csname plang@main.mv.base.lambada\endcsname{48.1}
\expandafter\def\csname plang@main.mv.base.mmlu\endcsname{41.9}
\expandafter\def\csname plang@main.mv.base.obqa\endcsname{34.2}
\expandafter\def\csname plang@main.mv.base.piqa\endcsname{70.4}
\expandafter\def\csname plang@main.mv.base.winog\endcsname{57.8}
\expandafter\def\csname plang@main.mv.base.avg\endcsname{55.8}
\expandafter\def\csname plang@main.mv.sft.arc-c\endcsname{38.8}
\expandafter\def\csname plang@main.mv.sft.arc-e\endcsname{70.2}
\expandafter\def\csname plang@main.mv.sft.boolq\endcsname{73.2}
\expandafter\def\csname plang@main.mv.sft.csqa\endcsname{49.6}
\expandafter\def\csname plang@main.mv.sft.copa\endcsname{70.0}
\expandafter\def\csname plang@main.mv.sft.hellas\endcsname{55.7}
\expandafter\def\csname plang@main.mv.sft.lambada\endcsname{49.6}
\expandafter\def\csname plang@main.mv.sft.mmlu\endcsname{42.7}
\expandafter\def\csname plang@main.mv.sft.obqa\endcsname{34.4}
\expandafter\def\csname plang@main.mv.sft.piqa\endcsname{70.0}
\expandafter\def\csname plang@main.mv.sft.winog\endcsname{58.2}
\expandafter\def\csname plang@main.mv.sft.avg\endcsname{55.7}
\expandafter\def\csname plang@main.mv.dpo.arc-c\endcsname{38.8}
\expandafter\def\csname plang@main.mv.dpo.arc-e\endcsname{70.2}
\expandafter\def\csname plang@main.mv.dpo.boolq\endcsname{73.2}
\expandafter\def\csname plang@main.mv.dpo.csqa\endcsname{50.0}
\expandafter\def\csname plang@main.mv.dpo.copa\endcsname{71.0}
\expandafter\def\csname plang@main.mv.dpo.hellas\endcsname{55.8}
\expandafter\def\csname plang@main.mv.dpo.lambada\endcsname{49.8}
\expandafter\def\csname plang@main.mv.dpo.mmlu\endcsname{42.7}
\expandafter\def\csname plang@main.mv.dpo.obqa\endcsname{34.4}
\expandafter\def\csname plang@main.mv.dpo.piqa\endcsname{70.0}
\expandafter\def\csname plang@main.mv.dpo.winog\endcsname{58.2}
\expandafter\def\csname plang@main.mv.dpo.avg\endcsname{55.8}
\expandafter\def\csname plang@main.mv16k.base.arc-c\endcsname{41.6}
\expandafter\def\csname plang@main.mv16k.base.arc-e\endcsname{71.4}
\expandafter\def\csname plang@main.mv16k.base.boolq\endcsname{72.6}
\expandafter\def\csname plang@main.mv16k.base.csqa\endcsname{48.8}
\expandafter\def\csname plang@main.mv16k.base.copa\endcsname{67.0}
\expandafter\def\csname plang@main.mv16k.base.hellas\endcsname{53.1}
\expandafter\def\csname plang@main.mv16k.base.lambada\endcsname{49.4}
\expandafter\def\csname plang@main.mv16k.base.mmlu\endcsname{41.1}
\expandafter\def\csname plang@main.mv16k.base.obqa\endcsname{31.8}
\expandafter\def\csname plang@main.mv16k.base.piqa\endcsname{69.7}
\expandafter\def\csname plang@main.mv16k.base.winog\endcsname{57.9}
\expandafter\def\csname plang@main.mv16k.base.avg\endcsname{55.0}
\expandafter\def\csname plang@main.mv16k.sft.arc-c\endcsname{39.2}
\expandafter\def\csname plang@main.mv16k.sft.arc-e\endcsname{70.2}
\expandafter\def\csname plang@main.mv16k.sft.boolq\endcsname{72.9}
\expandafter\def\csname plang@main.mv16k.sft.csqa\endcsname{50.4}
\expandafter\def\csname plang@main.mv16k.sft.copa\endcsname{69.0}
\expandafter\def\csname plang@main.mv16k.sft.hellas\endcsname{54.9}
\expandafter\def\csname plang@main.mv16k.sft.lambada\endcsname{50.0}
\expandafter\def\csname plang@main.mv16k.sft.mmlu\endcsname{41.9}
\expandafter\def\csname plang@main.mv16k.sft.obqa\endcsname{34.2}
\expandafter\def\csname plang@main.mv16k.sft.piqa\endcsname{69.9}
\expandafter\def\csname plang@main.mv16k.sft.winog\endcsname{57.5}
\expandafter\def\csname plang@main.mv16k.sft.avg\endcsname{55.5}
\expandafter\def\csname plang@main.mv16k.dpo.arc-c\endcsname{39.2}
\expandafter\def\csname plang@main.mv16k.dpo.arc-e\endcsname{70.5}
\expandafter\def\csname plang@main.mv16k.dpo.boolq\endcsname{72.9}
\expandafter\def\csname plang@main.mv16k.dpo.csqa\endcsname{50.3}
\expandafter\def\csname plang@main.mv16k.dpo.copa\endcsname{69.0}
\expandafter\def\csname plang@main.mv16k.dpo.hellas\endcsname{55.0}
\expandafter\def\csname plang@main.mv16k.dpo.lambada\endcsname{50.2}
\expandafter\def\csname plang@main.mv16k.dpo.mmlu\endcsname{42.0}
\expandafter\def\csname plang@main.mv16k.dpo.obqa\endcsname{34.4}
\expandafter\def\csname plang@main.mv16k.dpo.piqa\endcsname{69.8}
\expandafter\def\csname plang@main.mv16k.dpo.winog\endcsname{57.4}
\expandafter\def\csname plang@main.mv16k.dpo.avg\endcsname{55.5}
\expandafter\def\csname plang@main.qwen25.base.arc-c\endcsname{53.8}
\expandafter\def\csname plang@main.qwen25.base.arc-e\endcsname{80.5}
\expandafter\def\csname plang@main.qwen25.base.boolq\endcsname{78.4}
\expandafter\def\csname plang@main.qwen25.base.csqa\endcsname{75.8}
\expandafter\def\csname plang@main.qwen25.base.copa\endcsname{83.0}
\expandafter\def\csname plang@main.qwen25.base.hellas\endcsname{68.0}
\expandafter\def\csname plang@main.qwen25.base.lambada\endcsname{63.0}
\expandafter\def\csname plang@main.qwen25.base.mmlu\endcsname{61.0}
\expandafter\def\csname plang@main.qwen25.base.obqa\endcsname{40.8}
\expandafter\def\csname plang@main.qwen25.base.piqa\endcsname{77.1}
\expandafter\def\csname plang@main.qwen25.base.winog\endcsname{63.4}
\expandafter\def\csname plang@main.qwen25.base.avg\endcsname{67.7}
\expandafter\def\csname plang@main.qwen25.sft.arc-c\endcsname{51.2}
\expandafter\def\csname plang@main.qwen25.sft.arc-e\endcsname{79.0}
\expandafter\def\csname plang@main.qwen25.sft.boolq\endcsname{69.0}
\expandafter\def\csname plang@main.qwen25.sft.csqa\endcsname{76.6}
\expandafter\def\csname plang@main.qwen25.sft.copa\endcsname{82.0}
\expandafter\def\csname plang@main.qwen25.sft.hellas\endcsname{68.0}
\expandafter\def\csname plang@main.qwen25.sft.lambada\endcsname{60.7}
\expandafter\def\csname plang@main.qwen25.sft.mmlu\endcsname{60.5}
\expandafter\def\csname plang@main.qwen25.sft.obqa\endcsname{39.4}
\expandafter\def\csname plang@main.qwen25.sft.piqa\endcsname{77.0}
\expandafter\def\csname plang@main.qwen25.sft.winog\endcsname{62.4}
\expandafter\def\csname plang@main.qwen25.sft.avg\endcsname{66.0}
\expandafter\def\csname plang@main.qwen25.dpo.arc-c\endcsname{51.6}
\expandafter\def\csname plang@main.qwen25.dpo.arc-e\endcsname{79.1}
\expandafter\def\csname plang@main.qwen25.dpo.boolq\endcsname{69.3}
\expandafter\def\csname plang@main.qwen25.dpo.csqa\endcsname{76.6}
\expandafter\def\csname plang@main.qwen25.dpo.copa\endcsname{82.0}
\expandafter\def\csname plang@main.qwen25.dpo.hellas\endcsname{68.4}
\expandafter\def\csname plang@main.qwen25.dpo.lambada\endcsname{60.6}
\expandafter\def\csname plang@main.qwen25.dpo.mmlu\endcsname{60.6}
\expandafter\def\csname plang@main.qwen25.dpo.obqa\endcsname{39.2}
\expandafter\def\csname plang@main.qwen25.dpo.piqa\endcsname{77.0}
\expandafter\def\csname plang@main.qwen25.dpo.winog\endcsname{62.4}
\expandafter\def\csname plang@main.qwen25.dpo.avg\endcsname{66.1}
\expandafter\def\csname plang@main.qwen3.base.arc-c\endcsname{54.0}
\expandafter\def\csname plang@main.qwen3.base.arc-e\endcsname{82.2}
\expandafter\def\csname plang@main.qwen3.base.boolq\endcsname{82.6}
\expandafter\def\csname plang@main.qwen3.base.csqa\endcsname{75.8}
\expandafter\def\csname plang@main.qwen3.base.copa\endcsname{82.0}
\expandafter\def\csname plang@main.qwen3.base.hellas\endcsname{67.1}
\expandafter\def\csname plang@main.qwen3.base.lambada\endcsname{63.9}
\expandafter\def\csname plang@main.qwen3.base.mmlu\endcsname{62.7}
\expandafter\def\csname plang@main.qwen3.base.obqa\endcsname{39.0}
\expandafter\def\csname plang@main.qwen3.base.piqa\endcsname{76.6}
\expandafter\def\csname plang@main.qwen3.base.winog\endcsname{64.4}
\expandafter\def\csname plang@main.qwen3.base.avg\endcsname{68.2}
\expandafter\def\csname plang@main.qwen3.sft.arc-c\endcsname{53.0}
\expandafter\def\csname plang@main.qwen3.sft.arc-e\endcsname{80.7}
\expandafter\def\csname plang@main.qwen3.sft.boolq\endcsname{82.6}
\expandafter\def\csname plang@main.qwen3.sft.csqa\endcsname{76.5}
\expandafter\def\csname plang@main.qwen3.sft.copa\endcsname{80.0}
\expandafter\def\csname plang@main.qwen3.sft.hellas\endcsname{67.7}
\expandafter\def\csname plang@main.qwen3.sft.lambada\endcsname{61.9}
\expandafter\def\csname plang@main.qwen3.sft.mmlu\endcsname{62.9}
\expandafter\def\csname plang@main.qwen3.sft.obqa\endcsname{38.6}
\expandafter\def\csname plang@main.qwen3.sft.piqa\endcsname{76.1}
\expandafter\def\csname plang@main.qwen3.sft.winog\endcsname{63.9}
\expandafter\def\csname plang@main.qwen3.sft.avg\endcsname{67.6}
\expandafter\def\csname plang@main.qwen3.dpo.arc-c\endcsname{53.5}
\expandafter\def\csname plang@main.qwen3.dpo.arc-e\endcsname{80.9}
\expandafter\def\csname plang@main.qwen3.dpo.boolq\endcsname{82.7}
\expandafter\def\csname plang@main.qwen3.dpo.csqa\endcsname{76.4}
\expandafter\def\csname plang@main.qwen3.dpo.copa\endcsname{81.0}
\expandafter\def\csname plang@main.qwen3.dpo.hellas\endcsname{68.3}
\expandafter\def\csname plang@main.qwen3.dpo.lambada\endcsname{61.9}
\expandafter\def\csname plang@main.qwen3.dpo.mmlu\endcsname{63.0}
\expandafter\def\csname plang@main.qwen3.dpo.obqa\endcsname{39.0}
\expandafter\def\csname plang@main.qwen3.dpo.piqa\endcsname{76.3}
\expandafter\def\csname plang@main.qwen3.dpo.winog\endcsname{63.6}
\expandafter\def\csname plang@main.qwen3.dpo.avg\endcsname{67.9}
\expandafter\def\csname plang@main.smollm2.base.arc-c\endcsname{53.6}
\expandafter\def\csname plang@main.smollm2.base.arc-e\endcsname{79.6}
\expandafter\def\csname plang@main.smollm2.base.boolq\endcsname{74.3}
\expandafter\def\csname plang@main.smollm2.base.csqa\endcsname{60.5}
\expandafter\def\csname plang@main.smollm2.base.copa\endcsname{83.0}
\expandafter\def\csname plang@main.smollm2.base.hellas\endcsname{73.1}
\expandafter\def\csname plang@main.smollm2.base.lambada\endcsname{67.7}
\expandafter\def\csname plang@main.smollm2.base.mmlu\endcsname{50.4}
\expandafter\def\csname plang@main.smollm2.base.obqa\endcsname{44.6}
\expandafter\def\csname plang@main.smollm2.base.piqa\endcsname{78.9}
\expandafter\def\csname plang@main.smollm2.base.winog\endcsname{66.1}
\expandafter\def\csname plang@main.smollm2.base.avg\endcsname{66.5}
\expandafter\def\csname plang@main.smollm2.sft.arc-c\endcsname{52.4}
\expandafter\def\csname plang@main.smollm2.sft.arc-e\endcsname{80.5}
\expandafter\def\csname plang@main.smollm2.sft.boolq\endcsname{74.9}
\expandafter\def\csname plang@main.smollm2.sft.csqa\endcsname{60.2}
\expandafter\def\csname plang@main.smollm2.sft.copa\endcsname{85.0}
\expandafter\def\csname plang@main.smollm2.sft.hellas\endcsname{73.8}
\expandafter\def\csname plang@main.smollm2.sft.lambada\endcsname{69.7}
\expandafter\def\csname plang@main.smollm2.sft.mmlu\endcsname{49.2}
\expandafter\def\csname plang@main.smollm2.sft.obqa\endcsname{43.8}
\expandafter\def\csname plang@main.smollm2.sft.piqa\endcsname{78.7}
\expandafter\def\csname plang@main.smollm2.sft.winog\endcsname{67.1}
\expandafter\def\csname plang@main.smollm2.sft.avg\endcsname{66.8}
\expandafter\def\csname plang@main.smollm2.dpo.arc-c\endcsname{53.0}
\expandafter\def\csname plang@main.smollm2.dpo.arc-e\endcsname{80.7}
\expandafter\def\csname plang@main.smollm2.dpo.boolq\endcsname{74.8}
\expandafter\def\csname plang@main.smollm2.dpo.csqa\endcsname{60.5}
\expandafter\def\csname plang@main.smollm2.dpo.copa\endcsname{85.0}
\expandafter\def\csname plang@main.smollm2.dpo.hellas\endcsname{74.1}
\expandafter\def\csname plang@main.smollm2.dpo.lambada\endcsname{69.8}
\expandafter\def\csname plang@main.smollm2.dpo.mmlu\endcsname{49.3}
\expandafter\def\csname plang@main.smollm2.dpo.obqa\endcsname{43.6}
\expandafter\def\csname plang@main.smollm2.dpo.piqa\endcsname{78.7}
\expandafter\def\csname plang@main.smollm2.dpo.winog\endcsname{67.0}
\expandafter\def\csname plang@main.smollm2.dpo.avg\endcsname{67.0}
\expandafter\def\csname plang@main.fineweb.base.arc-c\endcsname{48.5}
\expandafter\def\csname plang@main.fineweb.base.arc-e\endcsname{76.9}
\expandafter\def\csname plang@main.fineweb.base.boolq\endcsname{64.9}
\expandafter\def\csname plang@main.fineweb.base.csqa\endcsname{21.1}
\expandafter\def\csname plang@main.fineweb.base.copa\endcsname{82.0}
\expandafter\def\csname plang@main.fineweb.base.hellas\endcsname{67.1}
\expandafter\def\csname plang@main.fineweb.base.lambada\endcsname{55.7}
\expandafter\def\csname plang@main.fineweb.base.mmlu\endcsname{26.1}
\expandafter\def\csname plang@main.fineweb.base.obqa\endcsname{42.4}
\expandafter\def\csname plang@main.fineweb.base.piqa\endcsname{77.1}
\expandafter\def\csname plang@main.fineweb.base.winog\endcsname{62.4}
\expandafter\def\csname plang@main.fineweb.base.avg\endcsname{56.7}
\expandafter\def\csname plang@main.fineweb.sft.arc-c\endcsname{48.1}
\expandafter\def\csname plang@main.fineweb.sft.arc-e\endcsname{78.5}
\expandafter\def\csname plang@main.fineweb.sft.boolq\endcsname{65.9}
\expandafter\def\csname plang@main.fineweb.sft.csqa\endcsname{19.7}
\expandafter\def\csname plang@main.fineweb.sft.copa\endcsname{83.0}
\expandafter\def\csname plang@main.fineweb.sft.hellas\endcsname{67.6}
\expandafter\def\csname plang@main.fineweb.sft.lambada\endcsname{59.2}
\expandafter\def\csname plang@main.fineweb.sft.mmlu\endcsname{27.0}
\expandafter\def\csname plang@main.fineweb.sft.obqa\endcsname{41.8}
\expandafter\def\csname plang@main.fineweb.sft.piqa\endcsname{77.0}
\expandafter\def\csname plang@main.fineweb.sft.winog\endcsname{63.2}
\expandafter\def\csname plang@main.fineweb.sft.avg\endcsname{57.4}
\expandafter\def\csname plang@main.fineweb.dpo.arc-c\endcsname{48.4}
\expandafter\def\csname plang@main.fineweb.dpo.arc-e\endcsname{78.5}
\expandafter\def\csname plang@main.fineweb.dpo.boolq\endcsname{65.9}
\expandafter\def\csname plang@main.fineweb.dpo.csqa\endcsname{19.7}
\expandafter\def\csname plang@main.fineweb.dpo.copa\endcsname{83.0}
\expandafter\def\csname plang@main.fineweb.dpo.hellas\endcsname{67.8}
\expandafter\def\csname plang@main.fineweb.dpo.lambada\endcsname{59.3}
\expandafter\def\csname plang@main.fineweb.dpo.mmlu\endcsname{26.9}
\expandafter\def\csname plang@main.fineweb.dpo.obqa\endcsname{42.0}
\expandafter\def\csname plang@main.fineweb.dpo.piqa\endcsname{77.1}
\expandafter\def\csname plang@main.fineweb.dpo.winog\endcsname{63.4}
\expandafter\def\csname plang@main.fineweb.dpo.avg\endcsname{57.5}
\expandafter\def\csname plang@main.nemotron.base.arc-c\endcsname{52.4}
\expandafter\def\csname plang@main.nemotron.base.arc-e\endcsname{80.9}
\expandafter\def\csname plang@main.nemotron.base.boolq\endcsname{77.4}
\expandafter\def\csname plang@main.nemotron.base.csqa\endcsname{48.6}
\expandafter\def\csname plang@main.nemotron.base.copa\endcsname{85.0}
\expandafter\def\csname plang@main.nemotron.base.hellas\endcsname{71.5}
\expandafter\def\csname plang@main.nemotron.base.lambada\endcsname{58.0}
\expandafter\def\csname plang@main.nemotron.base.mmlu\endcsname{46.4}
\expandafter\def\csname plang@main.nemotron.base.obqa\endcsname{42.0}
\expandafter\def\csname plang@main.nemotron.base.piqa\endcsname{78.7}
\expandafter\def\csname plang@main.nemotron.base.winog\endcsname{65.0}
\expandafter\def\csname plang@main.nemotron.base.avg\endcsname{64.2}
\expandafter\def\csname plang@main.nemotron.sft.arc-c\endcsname{52.3}
\expandafter\def\csname plang@main.nemotron.sft.arc-e\endcsname{80.8}
\expandafter\def\csname plang@main.nemotron.sft.boolq\endcsname{78.3}
\expandafter\def\csname plang@main.nemotron.sft.csqa\endcsname{47.8}
\expandafter\def\csname plang@main.nemotron.sft.copa\endcsname{84.0}
\expandafter\def\csname plang@main.nemotron.sft.hellas\endcsname{72.6}
\expandafter\def\csname plang@main.nemotron.sft.lambada\endcsname{61.3}
\expandafter\def\csname plang@main.nemotron.sft.mmlu\endcsname{45.1}
\expandafter\def\csname plang@main.nemotron.sft.obqa\endcsname{41.8}
\expandafter\def\csname plang@main.nemotron.sft.piqa\endcsname{79.1}
\expandafter\def\csname plang@main.nemotron.sft.winog\endcsname{65.4}
\expandafter\def\csname plang@main.nemotron.sft.avg\endcsname{64.4}
\expandafter\def\csname plang@main.nemotron.dpo.arc-c\endcsname{52.5}
\expandafter\def\csname plang@main.nemotron.dpo.arc-e\endcsname{80.9}
\expandafter\def\csname plang@main.nemotron.dpo.boolq\endcsname{78.4}
\expandafter\def\csname plang@main.nemotron.dpo.csqa\endcsname{47.8}
\expandafter\def\csname plang@main.nemotron.dpo.copa\endcsname{84.0}
\expandafter\def\csname plang@main.nemotron.dpo.hellas\endcsname{72.8}
\expandafter\def\csname plang@main.nemotron.dpo.lambada\endcsname{61.4}
\expandafter\def\csname plang@main.nemotron.dpo.mmlu\endcsname{45.1}
\expandafter\def\csname plang@main.nemotron.dpo.obqa\endcsname{41.8}
\expandafter\def\csname plang@main.nemotron.dpo.piqa\endcsname{79.1}
\expandafter\def\csname plang@main.nemotron.dpo.winog\endcsname{65.4}
\expandafter\def\csname plang@main.nemotron.dpo.avg\endcsname{64.5}
\expandafter\def\csname plang@main.nemotron16k.base.arc-c\endcsname{52.0}
\expandafter\def\csname plang@main.nemotron16k.base.arc-e\endcsname{80.7}
\expandafter\def\csname plang@main.nemotron16k.base.boolq\endcsname{77.1}
\expandafter\def\csname plang@main.nemotron16k.base.csqa\endcsname{50.6}
\expandafter\def\csname plang@main.nemotron16k.base.copa\endcsname{83.0}
\expandafter\def\csname plang@main.nemotron16k.base.hellas\endcsname{70.0}
\expandafter\def\csname plang@main.nemotron16k.base.lambada\endcsname{60.1}
\expandafter\def\csname plang@main.nemotron16k.base.mmlu\endcsname{46.5}
\expandafter\def\csname plang@main.nemotron16k.base.obqa\endcsname{41.8}
\expandafter\def\csname plang@main.nemotron16k.base.piqa\endcsname{78.1}
\expandafter\def\csname plang@main.nemotron16k.base.winog\endcsname{64.6}
\expandafter\def\csname plang@main.nemotron16k.base.avg\endcsname{64.1}
\expandafter\def\csname plang@main.nemotron16k.sft.arc-c\endcsname{52.0}
\expandafter\def\csname plang@main.nemotron16k.sft.arc-e\endcsname{80.0}
\expandafter\def\csname plang@main.nemotron16k.sft.boolq\endcsname{78.1}
\expandafter\def\csname plang@main.nemotron16k.sft.csqa\endcsname{52.2}
\expandafter\def\csname plang@main.nemotron16k.sft.copa\endcsname{83.0}
\expandafter\def\csname plang@main.nemotron16k.sft.hellas\endcsname{71.9}
\expandafter\def\csname plang@main.nemotron16k.sft.lambada\endcsname{60.2}
\expandafter\def\csname plang@main.nemotron16k.sft.mmlu\endcsname{46.8}
\expandafter\def\csname plang@main.nemotron16k.sft.obqa\endcsname{41.4}
\expandafter\def\csname plang@main.nemotron16k.sft.piqa\endcsname{78.5}
\expandafter\def\csname plang@main.nemotron16k.sft.winog\endcsname{64.2}
\expandafter\def\csname plang@main.nemotron16k.sft.avg\endcsname{64.4}
\expandafter\def\csname plang@main.nemotron16k.dpo.arc-c\endcsname{52.0}
\expandafter\def\csname plang@main.nemotron16k.dpo.arc-e\endcsname{80.3}
\expandafter\def\csname plang@main.nemotron16k.dpo.boolq\endcsname{78.0}
\expandafter\def\csname plang@main.nemotron16k.dpo.csqa\endcsname{52.7}
\expandafter\def\csname plang@main.nemotron16k.dpo.copa\endcsname{83.0}
\expandafter\def\csname plang@main.nemotron16k.dpo.hellas\endcsname{72.3}
\expandafter\def\csname plang@main.nemotron16k.dpo.lambada\endcsname{60.5}
\expandafter\def\csname plang@main.nemotron16k.dpo.mmlu\endcsname{46.7}
\expandafter\def\csname plang@main.nemotron16k.dpo.obqa\endcsname{41.4}
\expandafter\def\csname plang@main.nemotron16k.dpo.piqa\endcsname{78.2}
\expandafter\def\csname plang@main.nemotron16k.dpo.winog\endcsname{64.8}
\expandafter\def\csname plang@main.nemotron16k.dpo.avg\endcsname{64.5}
\expandafter\def\csname plang@main.dclm16k.base.arc-c\endcsname{45.2}
\expandafter\def\csname plang@main.dclm16k.base.arc-e\endcsname{75.3}
\expandafter\def\csname plang@main.dclm16k.base.boolq\endcsname{72.3}
\expandafter\def\csname plang@main.dclm16k.base.csqa\endcsname{20.6}
\expandafter\def\csname plang@main.dclm16k.base.copa\endcsname{88.0}
\expandafter\def\csname plang@main.dclm16k.base.hellas\endcsname{68.7}
\expandafter\def\csname plang@main.dclm16k.base.lambada\endcsname{68.9}
\expandafter\def\csname plang@main.dclm16k.base.mmlu\endcsname{23.4}
\expandafter\def\csname plang@main.dclm16k.base.obqa\endcsname{39.8}
\expandafter\def\csname plang@main.dclm16k.base.piqa\endcsname{78.1}
\expandafter\def\csname plang@main.dclm16k.base.winog\endcsname{66.1}
\expandafter\def\csname plang@main.dclm16k.base.avg\endcsname{58.8}
\expandafter\def\csname plang@main.dclm16k.sft.arc-c\endcsname{41.6}
\expandafter\def\csname plang@main.dclm16k.sft.arc-e\endcsname{73.4}
\expandafter\def\csname plang@main.dclm16k.sft.boolq\endcsname{70.5}
\expandafter\def\csname plang@main.dclm16k.sft.csqa\endcsname{20.1}
\expandafter\def\csname plang@main.dclm16k.sft.copa\endcsname{89.0}
\expandafter\def\csname plang@main.dclm16k.sft.hellas\endcsname{71.1}
\expandafter\def\csname plang@main.dclm16k.sft.lambada\endcsname{69.5}
\expandafter\def\csname plang@main.dclm16k.sft.mmlu\endcsname{24.8}
\expandafter\def\csname plang@main.dclm16k.sft.obqa\endcsname{39.0}
\expandafter\def\csname plang@main.dclm16k.sft.piqa\endcsname{78.5}
\expandafter\def\csname plang@main.dclm16k.sft.winog\endcsname{66.2}
\expandafter\def\csname plang@main.dclm16k.sft.avg\endcsname{58.5}
\expandafter\def\csname plang@main.dclm16k.dpo.arc-c\endcsname{41.4}
\expandafter\def\csname plang@main.dclm16k.dpo.arc-e\endcsname{73.3}
\expandafter\def\csname plang@main.dclm16k.dpo.boolq\endcsname{70.3}
\expandafter\def\csname plang@main.dclm16k.dpo.csqa\endcsname{20.6}
\expandafter\def\csname plang@main.dclm16k.dpo.copa\endcsname{88.0}
\expandafter\def\csname plang@main.dclm16k.dpo.hellas\endcsname{71.2}
\expandafter\def\csname plang@main.dclm16k.dpo.lambada\endcsname{69.7}
\expandafter\def\csname plang@main.dclm16k.dpo.mmlu\endcsname{25.0}
\expandafter\def\csname plang@main.dclm16k.dpo.obqa\endcsname{39.2}
\expandafter\def\csname plang@main.dclm16k.dpo.piqa\endcsname{78.6}
\expandafter\def\csname plang@main.dclm16k.dpo.winog\endcsname{66.1}
\expandafter\def\csname plang@main.dclm16k.dpo.avg\endcsname{58.5}
\expandafter\def\csname plang@main.comma.arc-c.min\endcsname{36.2}
\expandafter\def\csname plang@main.comma.arc-c.max\endcsname{36.7}
\expandafter\def\csname plang@main.comma.arc-c.range\endcsname{36.2 to 36.7}
\expandafter\def\csname plang@main.comma.post.arc-c.min\endcsname{36.5}
\expandafter\def\csname plang@main.comma.post.arc-c.max\endcsname{36.7}
\expandafter\def\csname plang@main.comma.post.arc-c.range\endcsname{36.5 to 36.7}
\expandafter\def\csname plang@main.comma.arc-e.min\endcsname{63.1}
\expandafter\def\csname plang@main.comma.arc-e.max\endcsname{64.7}
\expandafter\def\csname plang@main.comma.arc-e.range\endcsname{63.1 to 64.7}
\expandafter\def\csname plang@main.comma.post.arc-e.min\endcsname{64.6}
\expandafter\def\csname plang@main.comma.post.arc-e.max\endcsname{64.7}
\expandafter\def\csname plang@main.comma.post.arc-e.range\endcsname{64.6 to 64.7}
\expandafter\def\csname plang@main.comma.boolq.min\endcsname{63.2}
\expandafter\def\csname plang@main.comma.boolq.max\endcsname{64.7}
\expandafter\def\csname plang@main.comma.boolq.range\endcsname{63.2 to 64.7}
\expandafter\def\csname plang@main.comma.post.boolq.min\endcsname{64.1}
\expandafter\def\csname plang@main.comma.post.boolq.max\endcsname{64.7}
\expandafter\def\csname plang@main.comma.post.boolq.range\endcsname{64.1 to 64.7}
\expandafter\def\csname plang@main.comma.csqa.min\endcsname{20.3}
\expandafter\def\csname plang@main.comma.csqa.max\endcsname{20.5}
\expandafter\def\csname plang@main.comma.csqa.range\endcsname{20.3 to 20.5}
\expandafter\def\csname plang@main.comma.post.csqa.min\endcsname{20.3}
\expandafter\def\csname plang@main.comma.post.csqa.max\endcsname{20.5}
\expandafter\def\csname plang@main.comma.post.csqa.range\endcsname{20.3 to 20.5}
\expandafter\def\csname plang@main.comma.copa.min\endcsname{70.0}
\expandafter\def\csname plang@main.comma.copa.max\endcsname{74.0}
\expandafter\def\csname plang@main.comma.copa.range\endcsname{70.0 to 74.0}
\expandafter\def\csname plang@main.comma.post.copa.min\endcsname{74.0}
\expandafter\def\csname plang@main.comma.post.copa.max\endcsname{74.0}
\expandafter\def\csname plang@main.comma.post.copa.range\endcsname{74.0}
\expandafter\def\csname plang@main.comma.hellas.min\endcsname{53.5}
\expandafter\def\csname plang@main.comma.hellas.max\endcsname{54.2}
\expandafter\def\csname plang@main.comma.hellas.range\endcsname{53.5 to 54.2}
\expandafter\def\csname plang@main.comma.post.hellas.min\endcsname{54.0}
\expandafter\def\csname plang@main.comma.post.hellas.max\endcsname{54.2}
\expandafter\def\csname plang@main.comma.post.hellas.range\endcsname{54.0 to 54.2}
\expandafter\def\csname plang@main.comma.lambada.min\endcsname{54.5}
\expandafter\def\csname plang@main.comma.lambada.max\endcsname{57.3}
\expandafter\def\csname plang@main.comma.lambada.range\endcsname{54.5 to 57.3}
\expandafter\def\csname plang@main.comma.post.lambada.min\endcsname{57.0}
\expandafter\def\csname plang@main.comma.post.lambada.max\endcsname{57.3}
\expandafter\def\csname plang@main.comma.post.lambada.range\endcsname{57.0 to 57.3}
\expandafter\def\csname plang@main.comma.mmlu.min\endcsname{26.5}
\expandafter\def\csname plang@main.comma.mmlu.max\endcsname{27.2}
\expandafter\def\csname plang@main.comma.mmlu.range\endcsname{26.5 to 27.2}
\expandafter\def\csname plang@main.comma.post.mmlu.min\endcsname{27.2}
\expandafter\def\csname plang@main.comma.post.mmlu.max\endcsname{27.2}
\expandafter\def\csname plang@main.comma.post.mmlu.range\endcsname{27.2}
\expandafter\def\csname plang@main.comma.obqa.min\endcsname{32.6}
\expandafter\def\csname plang@main.comma.obqa.max\endcsname{33.2}
\expandafter\def\csname plang@main.comma.obqa.range\endcsname{32.6 to 33.2}
\expandafter\def\csname plang@main.comma.post.obqa.min\endcsname{33.2}
\expandafter\def\csname plang@main.comma.post.obqa.max\endcsname{33.2}
\expandafter\def\csname plang@main.comma.post.obqa.range\endcsname{33.2}
\expandafter\def\csname plang@main.comma.piqa.min\endcsname{71.2}
\expandafter\def\csname plang@main.comma.piqa.max\endcsname{71.9}
\expandafter\def\csname plang@main.comma.piqa.range\endcsname{71.2 to 71.9}
\expandafter\def\csname plang@main.comma.post.piqa.min\endcsname{71.9}
\expandafter\def\csname plang@main.comma.post.piqa.max\endcsname{71.9}
\expandafter\def\csname plang@main.comma.post.piqa.range\endcsname{71.9}
\expandafter\def\csname plang@main.comma.winog.min\endcsname{59.3}
\expandafter\def\csname plang@main.comma.winog.max\endcsname{60.9}
\expandafter\def\csname plang@main.comma.winog.range\endcsname{59.3 to 60.9}
\expandafter\def\csname plang@main.comma.post.winog.min\endcsname{60.9}
\expandafter\def\csname plang@main.comma.post.winog.max\endcsname{60.9}
\expandafter\def\csname plang@main.comma.post.winog.range\endcsname{60.9}
\expandafter\def\csname plang@main.comma.avg.min\endcsname{50.0}
\expandafter\def\csname plang@main.comma.avg.max\endcsname{51.4}
\expandafter\def\csname plang@main.comma.avg.range\endcsname{50.0 to 51.4}
\expandafter\def\csname plang@main.comma.post.avg.min\endcsname{51.3}
\expandafter\def\csname plang@main.comma.post.avg.max\endcsname{51.4}
\expandafter\def\csname plang@main.comma.post.avg.range\endcsname{51.3 to 51.4}
\expandafter\def\csname plang@main.mv.arc-c.min\endcsname{38.8}
\expandafter\def\csname plang@main.mv.arc-c.max\endcsname{40.3}
\expandafter\def\csname plang@main.mv.arc-c.range\endcsname{38.8 to 40.3}
\expandafter\def\csname plang@main.mv.post.arc-c.min\endcsname{38.8}
\expandafter\def\csname plang@main.mv.post.arc-c.max\endcsname{38.8}
\expandafter\def\csname plang@main.mv.post.arc-c.range\endcsname{38.8}
\expandafter\def\csname plang@main.mv.arc-e.min\endcsname{70.2}
\expandafter\def\csname plang@main.mv.arc-e.max\endcsname{70.9}
\expandafter\def\csname plang@main.mv.arc-e.range\endcsname{70.2 to 70.9}
\expandafter\def\csname plang@main.mv.post.arc-e.min\endcsname{70.2}
\expandafter\def\csname plang@main.mv.post.arc-e.max\endcsname{70.2}
\expandafter\def\csname plang@main.mv.post.arc-e.range\endcsname{70.2}
\expandafter\def\csname plang@main.mv.boolq.min\endcsname{73.2}
\expandafter\def\csname plang@main.mv.boolq.max\endcsname{73.5}
\expandafter\def\csname plang@main.mv.boolq.range\endcsname{73.2 to 73.5}
\expandafter\def\csname plang@main.mv.post.boolq.min\endcsname{73.2}
\expandafter\def\csname plang@main.mv.post.boolq.max\endcsname{73.2}
\expandafter\def\csname plang@main.mv.post.boolq.range\endcsname{73.2}
\expandafter\def\csname plang@main.mv.csqa.min\endcsname{49.6}
\expandafter\def\csname plang@main.mv.csqa.max\endcsname{51.4}
\expandafter\def\csname plang@main.mv.csqa.range\endcsname{49.6 to 51.4}
\expandafter\def\csname plang@main.mv.post.csqa.min\endcsname{49.6}
\expandafter\def\csname plang@main.mv.post.csqa.max\endcsname{50.0}
\expandafter\def\csname plang@main.mv.post.csqa.range\endcsname{49.6 to 50.0}
\expandafter\def\csname plang@main.mv.copa.min\endcsname{70.0}
\expandafter\def\csname plang@main.mv.copa.max\endcsname{71.0}
\expandafter\def\csname plang@main.mv.copa.range\endcsname{70.0 to 71.0}
\expandafter\def\csname plang@main.mv.post.copa.min\endcsname{70.0}
\expandafter\def\csname plang@main.mv.post.copa.max\endcsname{71.0}
\expandafter\def\csname plang@main.mv.post.copa.range\endcsname{70.0 to 71.0}
\expandafter\def\csname plang@main.mv.hellas.min\endcsname{54.5}
\expandafter\def\csname plang@main.mv.hellas.max\endcsname{55.8}
\expandafter\def\csname plang@main.mv.hellas.range\endcsname{54.5 to 55.8}
\expandafter\def\csname plang@main.mv.post.hellas.min\endcsname{55.7}
\expandafter\def\csname plang@main.mv.post.hellas.max\endcsname{55.8}
\expandafter\def\csname plang@main.mv.post.hellas.range\endcsname{55.7 to 55.8}
\expandafter\def\csname plang@main.mv.lambada.min\endcsname{48.1}
\expandafter\def\csname plang@main.mv.lambada.max\endcsname{49.8}
\expandafter\def\csname plang@main.mv.lambada.range\endcsname{48.1 to 49.8}
\expandafter\def\csname plang@main.mv.post.lambada.min\endcsname{49.6}
\expandafter\def\csname plang@main.mv.post.lambada.max\endcsname{49.8}
\expandafter\def\csname plang@main.mv.post.lambada.range\endcsname{49.6 to 49.8}
\expandafter\def\csname plang@main.mv.mmlu.min\endcsname{41.9}
\expandafter\def\csname plang@main.mv.mmlu.max\endcsname{42.7}
\expandafter\def\csname plang@main.mv.mmlu.range\endcsname{41.9 to 42.7}
\expandafter\def\csname plang@main.mv.post.mmlu.min\endcsname{42.7}
\expandafter\def\csname plang@main.mv.post.mmlu.max\endcsname{42.7}
\expandafter\def\csname plang@main.mv.post.mmlu.range\endcsname{42.7}
\expandafter\def\csname plang@main.mv.obqa.min\endcsname{34.2}
\expandafter\def\csname plang@main.mv.obqa.max\endcsname{34.4}
\expandafter\def\csname plang@main.mv.obqa.range\endcsname{34.2 to 34.4}
\expandafter\def\csname plang@main.mv.post.obqa.min\endcsname{34.4}
\expandafter\def\csname plang@main.mv.post.obqa.max\endcsname{34.4}
\expandafter\def\csname plang@main.mv.post.obqa.range\endcsname{34.4}
\expandafter\def\csname plang@main.mv.piqa.min\endcsname{70.0}
\expandafter\def\csname plang@main.mv.piqa.max\endcsname{70.4}
\expandafter\def\csname plang@main.mv.piqa.range\endcsname{70.0 to 70.4}
\expandafter\def\csname plang@main.mv.post.piqa.min\endcsname{70.0}
\expandafter\def\csname plang@main.mv.post.piqa.max\endcsname{70.0}
\expandafter\def\csname plang@main.mv.post.piqa.range\endcsname{70.0}
\expandafter\def\csname plang@main.mv.winog.min\endcsname{57.8}
\expandafter\def\csname plang@main.mv.winog.max\endcsname{58.2}
\expandafter\def\csname plang@main.mv.winog.range\endcsname{57.8 to 58.2}
\expandafter\def\csname plang@main.mv.post.winog.min\endcsname{58.2}
\expandafter\def\csname plang@main.mv.post.winog.max\endcsname{58.2}
\expandafter\def\csname plang@main.mv.post.winog.range\endcsname{58.2}
\expandafter\def\csname plang@main.mv.avg.min\endcsname{55.7}
\expandafter\def\csname plang@main.mv.avg.max\endcsname{55.8}
\expandafter\def\csname plang@main.mv.avg.range\endcsname{55.7 to 55.8}
\expandafter\def\csname plang@main.mv.post.avg.min\endcsname{55.7}
\expandafter\def\csname plang@main.mv.post.avg.max\endcsname{55.8}
\expandafter\def\csname plang@main.mv.post.avg.range\endcsname{55.7 to 55.8}
\expandafter\def\csname plang@main.mv16k.arc-c.min\endcsname{39.2}
\expandafter\def\csname plang@main.mv16k.arc-c.max\endcsname{41.6}
\expandafter\def\csname plang@main.mv16k.arc-c.range\endcsname{39.2 to 41.6}
\expandafter\def\csname plang@main.mv16k.post.arc-c.min\endcsname{39.2}
\expandafter\def\csname plang@main.mv16k.post.arc-c.max\endcsname{39.2}
\expandafter\def\csname plang@main.mv16k.post.arc-c.range\endcsname{39.2}
\expandafter\def\csname plang@main.mv16k.arc-e.min\endcsname{70.2}
\expandafter\def\csname plang@main.mv16k.arc-e.max\endcsname{71.4}
\expandafter\def\csname plang@main.mv16k.arc-e.range\endcsname{70.2 to 71.4}
\expandafter\def\csname plang@main.mv16k.post.arc-e.min\endcsname{70.2}
\expandafter\def\csname plang@main.mv16k.post.arc-e.max\endcsname{70.5}
\expandafter\def\csname plang@main.mv16k.post.arc-e.range\endcsname{70.2 to 70.5}
\expandafter\def\csname plang@main.mv16k.boolq.min\endcsname{72.6}
\expandafter\def\csname plang@main.mv16k.boolq.max\endcsname{72.9}
\expandafter\def\csname plang@main.mv16k.boolq.range\endcsname{72.6 to 72.9}
\expandafter\def\csname plang@main.mv16k.post.boolq.min\endcsname{72.9}
\expandafter\def\csname plang@main.mv16k.post.boolq.max\endcsname{72.9}
\expandafter\def\csname plang@main.mv16k.post.boolq.range\endcsname{72.9}
\expandafter\def\csname plang@main.mv16k.csqa.min\endcsname{48.8}
\expandafter\def\csname plang@main.mv16k.csqa.max\endcsname{50.4}
\expandafter\def\csname plang@main.mv16k.csqa.range\endcsname{48.8 to 50.4}
\expandafter\def\csname plang@main.mv16k.post.csqa.min\endcsname{50.3}
\expandafter\def\csname plang@main.mv16k.post.csqa.max\endcsname{50.4}
\expandafter\def\csname plang@main.mv16k.post.csqa.range\endcsname{50.3 to 50.4}
\expandafter\def\csname plang@main.mv16k.copa.min\endcsname{67.0}
\expandafter\def\csname plang@main.mv16k.copa.max\endcsname{69.0}
\expandafter\def\csname plang@main.mv16k.copa.range\endcsname{67.0 to 69.0}
\expandafter\def\csname plang@main.mv16k.post.copa.min\endcsname{69.0}
\expandafter\def\csname plang@main.mv16k.post.copa.max\endcsname{69.0}
\expandafter\def\csname plang@main.mv16k.post.copa.range\endcsname{69.0}
\expandafter\def\csname plang@main.mv16k.hellas.min\endcsname{53.1}
\expandafter\def\csname plang@main.mv16k.hellas.max\endcsname{55.0}
\expandafter\def\csname plang@main.mv16k.hellas.range\endcsname{53.1 to 55.0}
\expandafter\def\csname plang@main.mv16k.post.hellas.min\endcsname{54.9}
\expandafter\def\csname plang@main.mv16k.post.hellas.max\endcsname{55.0}
\expandafter\def\csname plang@main.mv16k.post.hellas.range\endcsname{54.9 to 55.0}
\expandafter\def\csname plang@main.mv16k.lambada.min\endcsname{49.4}
\expandafter\def\csname plang@main.mv16k.lambada.max\endcsname{50.2}
\expandafter\def\csname plang@main.mv16k.lambada.range\endcsname{49.4 to 50.2}
\expandafter\def\csname plang@main.mv16k.post.lambada.min\endcsname{50.0}
\expandafter\def\csname plang@main.mv16k.post.lambada.max\endcsname{50.2}
\expandafter\def\csname plang@main.mv16k.post.lambada.range\endcsname{50.0 to 50.2}
\expandafter\def\csname plang@main.mv16k.mmlu.min\endcsname{41.1}
\expandafter\def\csname plang@main.mv16k.mmlu.max\endcsname{42.0}
\expandafter\def\csname plang@main.mv16k.mmlu.range\endcsname{41.1 to 42.0}
\expandafter\def\csname plang@main.mv16k.post.mmlu.min\endcsname{41.9}
\expandafter\def\csname plang@main.mv16k.post.mmlu.max\endcsname{42.0}
\expandafter\def\csname plang@main.mv16k.post.mmlu.range\endcsname{41.9 to 42.0}
\expandafter\def\csname plang@main.mv16k.obqa.min\endcsname{31.8}
\expandafter\def\csname plang@main.mv16k.obqa.max\endcsname{34.4}
\expandafter\def\csname plang@main.mv16k.obqa.range\endcsname{31.8 to 34.4}
\expandafter\def\csname plang@main.mv16k.post.obqa.min\endcsname{34.2}
\expandafter\def\csname plang@main.mv16k.post.obqa.max\endcsname{34.4}
\expandafter\def\csname plang@main.mv16k.post.obqa.range\endcsname{34.2 to 34.4}
\expandafter\def\csname plang@main.mv16k.piqa.min\endcsname{69.7}
\expandafter\def\csname plang@main.mv16k.piqa.max\endcsname{69.9}
\expandafter\def\csname plang@main.mv16k.piqa.range\endcsname{69.7 to 69.9}
\expandafter\def\csname plang@main.mv16k.post.piqa.min\endcsname{69.8}
\expandafter\def\csname plang@main.mv16k.post.piqa.max\endcsname{69.9}
\expandafter\def\csname plang@main.mv16k.post.piqa.range\endcsname{69.8 to 69.9}
\expandafter\def\csname plang@main.mv16k.winog.min\endcsname{57.4}
\expandafter\def\csname plang@main.mv16k.winog.max\endcsname{57.9}
\expandafter\def\csname plang@main.mv16k.winog.range\endcsname{57.4 to 57.9}
\expandafter\def\csname plang@main.mv16k.post.winog.min\endcsname{57.4}
\expandafter\def\csname plang@main.mv16k.post.winog.max\endcsname{57.5}
\expandafter\def\csname plang@main.mv16k.post.winog.range\endcsname{57.4 to 57.5}
\expandafter\def\csname plang@main.mv16k.avg.min\endcsname{55.0}
\expandafter\def\csname plang@main.mv16k.avg.max\endcsname{55.5}
\expandafter\def\csname plang@main.mv16k.avg.range\endcsname{55.0 to 55.5}
\expandafter\def\csname plang@main.mv16k.post.avg.min\endcsname{55.5}
\expandafter\def\csname plang@main.mv16k.post.avg.max\endcsname{55.5}
\expandafter\def\csname plang@main.mv16k.post.avg.range\endcsname{55.5}
\expandafter\def\csname plang@main.qwen25.arc-c.min\endcsname{51.2}
\expandafter\def\csname plang@main.qwen25.arc-c.max\endcsname{53.8}
\expandafter\def\csname plang@main.qwen25.arc-c.range\endcsname{51.2 to 53.8}
\expandafter\def\csname plang@main.qwen25.post.arc-c.min\endcsname{51.2}
\expandafter\def\csname plang@main.qwen25.post.arc-c.max\endcsname{51.6}
\expandafter\def\csname plang@main.qwen25.post.arc-c.range\endcsname{51.2 to 51.6}
\expandafter\def\csname plang@main.qwen25.arc-e.min\endcsname{79.0}
\expandafter\def\csname plang@main.qwen25.arc-e.max\endcsname{80.5}
\expandafter\def\csname plang@main.qwen25.arc-e.range\endcsname{79.0 to 80.5}
\expandafter\def\csname plang@main.qwen25.post.arc-e.min\endcsname{79.0}
\expandafter\def\csname plang@main.qwen25.post.arc-e.max\endcsname{79.1}
\expandafter\def\csname plang@main.qwen25.post.arc-e.range\endcsname{79.0 to 79.1}
\expandafter\def\csname plang@main.qwen25.boolq.min\endcsname{69.0}
\expandafter\def\csname plang@main.qwen25.boolq.max\endcsname{78.4}
\expandafter\def\csname plang@main.qwen25.boolq.range\endcsname{69.0 to 78.4}
\expandafter\def\csname plang@main.qwen25.post.boolq.min\endcsname{69.0}
\expandafter\def\csname plang@main.qwen25.post.boolq.max\endcsname{69.3}
\expandafter\def\csname plang@main.qwen25.post.boolq.range\endcsname{69.0 to 69.3}
\expandafter\def\csname plang@main.qwen25.csqa.min\endcsname{75.8}
\expandafter\def\csname plang@main.qwen25.csqa.max\endcsname{76.6}
\expandafter\def\csname plang@main.qwen25.csqa.range\endcsname{75.8 to 76.6}
\expandafter\def\csname plang@main.qwen25.post.csqa.min\endcsname{76.6}
\expandafter\def\csname plang@main.qwen25.post.csqa.max\endcsname{76.6}
\expandafter\def\csname plang@main.qwen25.post.csqa.range\endcsname{76.6}
\expandafter\def\csname plang@main.qwen25.copa.min\endcsname{82.0}
\expandafter\def\csname plang@main.qwen25.copa.max\endcsname{83.0}
\expandafter\def\csname plang@main.qwen25.copa.range\endcsname{82.0 to 83.0}
\expandafter\def\csname plang@main.qwen25.post.copa.min\endcsname{82.0}
\expandafter\def\csname plang@main.qwen25.post.copa.max\endcsname{82.0}
\expandafter\def\csname plang@main.qwen25.post.copa.range\endcsname{82.0}
\expandafter\def\csname plang@main.qwen25.hellas.min\endcsname{68.0}
\expandafter\def\csname plang@main.qwen25.hellas.max\endcsname{68.4}
\expandafter\def\csname plang@main.qwen25.hellas.range\endcsname{68.0 to 68.4}
\expandafter\def\csname plang@main.qwen25.post.hellas.min\endcsname{68.0}
\expandafter\def\csname plang@main.qwen25.post.hellas.max\endcsname{68.4}
\expandafter\def\csname plang@main.qwen25.post.hellas.range\endcsname{68.0 to 68.4}
\expandafter\def\csname plang@main.qwen25.lambada.min\endcsname{60.6}
\expandafter\def\csname plang@main.qwen25.lambada.max\endcsname{63.0}
\expandafter\def\csname plang@main.qwen25.lambada.range\endcsname{60.6 to 63.0}
\expandafter\def\csname plang@main.qwen25.post.lambada.min\endcsname{60.6}
\expandafter\def\csname plang@main.qwen25.post.lambada.max\endcsname{60.7}
\expandafter\def\csname plang@main.qwen25.post.lambada.range\endcsname{60.6 to 60.7}
\expandafter\def\csname plang@main.qwen25.mmlu.min\endcsname{60.5}
\expandafter\def\csname plang@main.qwen25.mmlu.max\endcsname{61.0}
\expandafter\def\csname plang@main.qwen25.mmlu.range\endcsname{60.5 to 61.0}
\expandafter\def\csname plang@main.qwen25.post.mmlu.min\endcsname{60.5}
\expandafter\def\csname plang@main.qwen25.post.mmlu.max\endcsname{60.6}
\expandafter\def\csname plang@main.qwen25.post.mmlu.range\endcsname{60.5 to 60.6}
\expandafter\def\csname plang@main.qwen25.obqa.min\endcsname{39.2}
\expandafter\def\csname plang@main.qwen25.obqa.max\endcsname{40.8}
\expandafter\def\csname plang@main.qwen25.obqa.range\endcsname{39.2 to 40.8}
\expandafter\def\csname plang@main.qwen25.post.obqa.min\endcsname{39.2}
\expandafter\def\csname plang@main.qwen25.post.obqa.max\endcsname{39.4}
\expandafter\def\csname plang@main.qwen25.post.obqa.range\endcsname{39.2 to 39.4}
\expandafter\def\csname plang@main.qwen25.piqa.min\endcsname{77.0}
\expandafter\def\csname plang@main.qwen25.piqa.max\endcsname{77.1}
\expandafter\def\csname plang@main.qwen25.piqa.range\endcsname{77.0 to 77.1}
\expandafter\def\csname plang@main.qwen25.post.piqa.min\endcsname{77.0}
\expandafter\def\csname plang@main.qwen25.post.piqa.max\endcsname{77.0}
\expandafter\def\csname plang@main.qwen25.post.piqa.range\endcsname{77.0}
\expandafter\def\csname plang@main.qwen25.winog.min\endcsname{62.4}
\expandafter\def\csname plang@main.qwen25.winog.max\endcsname{63.4}
\expandafter\def\csname plang@main.qwen25.winog.range\endcsname{62.4 to 63.4}
\expandafter\def\csname plang@main.qwen25.post.winog.min\endcsname{62.4}
\expandafter\def\csname plang@main.qwen25.post.winog.max\endcsname{62.4}
\expandafter\def\csname plang@main.qwen25.post.winog.range\endcsname{62.4}
\expandafter\def\csname plang@main.qwen25.avg.min\endcsname{66.0}
\expandafter\def\csname plang@main.qwen25.avg.max\endcsname{67.7}
\expandafter\def\csname plang@main.qwen25.avg.range\endcsname{66.0 to 67.7}
\expandafter\def\csname plang@main.qwen25.post.avg.min\endcsname{66.0}
\expandafter\def\csname plang@main.qwen25.post.avg.max\endcsname{66.1}
\expandafter\def\csname plang@main.qwen25.post.avg.range\endcsname{66.0 to 66.1}
\expandafter\def\csname plang@main.qwen3.arc-c.min\endcsname{53.0}
\expandafter\def\csname plang@main.qwen3.arc-c.max\endcsname{54.0}
\expandafter\def\csname plang@main.qwen3.arc-c.range\endcsname{53.0 to 54.0}
\expandafter\def\csname plang@main.qwen3.post.arc-c.min\endcsname{53.0}
\expandafter\def\csname plang@main.qwen3.post.arc-c.max\endcsname{53.5}
\expandafter\def\csname plang@main.qwen3.post.arc-c.range\endcsname{53.0 to 53.5}
\expandafter\def\csname plang@main.qwen3.arc-e.min\endcsname{80.7}
\expandafter\def\csname plang@main.qwen3.arc-e.max\endcsname{82.2}
\expandafter\def\csname plang@main.qwen3.arc-e.range\endcsname{80.7 to 82.2}
\expandafter\def\csname plang@main.qwen3.post.arc-e.min\endcsname{80.7}
\expandafter\def\csname plang@main.qwen3.post.arc-e.max\endcsname{80.9}
\expandafter\def\csname plang@main.qwen3.post.arc-e.range\endcsname{80.7 to 80.9}
\expandafter\def\csname plang@main.qwen3.boolq.min\endcsname{82.6}
\expandafter\def\csname plang@main.qwen3.boolq.max\endcsname{82.7}
\expandafter\def\csname plang@main.qwen3.boolq.range\endcsname{82.6 to 82.7}
\expandafter\def\csname plang@main.qwen3.post.boolq.min\endcsname{82.6}
\expandafter\def\csname plang@main.qwen3.post.boolq.max\endcsname{82.7}
\expandafter\def\csname plang@main.qwen3.post.boolq.range\endcsname{82.6 to 82.7}
\expandafter\def\csname plang@main.qwen3.csqa.min\endcsname{75.8}
\expandafter\def\csname plang@main.qwen3.csqa.max\endcsname{76.5}
\expandafter\def\csname plang@main.qwen3.csqa.range\endcsname{75.8 to 76.5}
\expandafter\def\csname plang@main.qwen3.post.csqa.min\endcsname{76.4}
\expandafter\def\csname plang@main.qwen3.post.csqa.max\endcsname{76.5}
\expandafter\def\csname plang@main.qwen3.post.csqa.range\endcsname{76.4 to 76.5}
\expandafter\def\csname plang@main.qwen3.copa.min\endcsname{80.0}
\expandafter\def\csname plang@main.qwen3.copa.max\endcsname{82.0}
\expandafter\def\csname plang@main.qwen3.copa.range\endcsname{80.0 to 82.0}
\expandafter\def\csname plang@main.qwen3.post.copa.min\endcsname{80.0}
\expandafter\def\csname plang@main.qwen3.post.copa.max\endcsname{81.0}
\expandafter\def\csname plang@main.qwen3.post.copa.range\endcsname{80.0 to 81.0}
\expandafter\def\csname plang@main.qwen3.hellas.min\endcsname{67.1}
\expandafter\def\csname plang@main.qwen3.hellas.max\endcsname{68.3}
\expandafter\def\csname plang@main.qwen3.hellas.range\endcsname{67.1 to 68.3}
\expandafter\def\csname plang@main.qwen3.post.hellas.min\endcsname{67.7}
\expandafter\def\csname plang@main.qwen3.post.hellas.max\endcsname{68.3}
\expandafter\def\csname plang@main.qwen3.post.hellas.range\endcsname{67.7 to 68.3}
\expandafter\def\csname plang@main.qwen3.lambada.min\endcsname{61.9}
\expandafter\def\csname plang@main.qwen3.lambada.max\endcsname{63.9}
\expandafter\def\csname plang@main.qwen3.lambada.range\endcsname{61.9 to 63.9}
\expandafter\def\csname plang@main.qwen3.post.lambada.min\endcsname{61.9}
\expandafter\def\csname plang@main.qwen3.post.lambada.max\endcsname{61.9}
\expandafter\def\csname plang@main.qwen3.post.lambada.range\endcsname{61.9}
\expandafter\def\csname plang@main.qwen3.mmlu.min\endcsname{62.7}
\expandafter\def\csname plang@main.qwen3.mmlu.max\endcsname{63.0}
\expandafter\def\csname plang@main.qwen3.mmlu.range\endcsname{62.7 to 63.0}
\expandafter\def\csname plang@main.qwen3.post.mmlu.min\endcsname{62.9}
\expandafter\def\csname plang@main.qwen3.post.mmlu.max\endcsname{63.0}
\expandafter\def\csname plang@main.qwen3.post.mmlu.range\endcsname{62.9 to 63.0}
\expandafter\def\csname plang@main.qwen3.obqa.min\endcsname{38.6}
\expandafter\def\csname plang@main.qwen3.obqa.max\endcsname{39.0}
\expandafter\def\csname plang@main.qwen3.obqa.range\endcsname{38.6 to 39.0}
\expandafter\def\csname plang@main.qwen3.post.obqa.min\endcsname{38.6}
\expandafter\def\csname plang@main.qwen3.post.obqa.max\endcsname{39.0}
\expandafter\def\csname plang@main.qwen3.post.obqa.range\endcsname{38.6 to 39.0}
\expandafter\def\csname plang@main.qwen3.piqa.min\endcsname{76.1}
\expandafter\def\csname plang@main.qwen3.piqa.max\endcsname{76.6}
\expandafter\def\csname plang@main.qwen3.piqa.range\endcsname{76.1 to 76.6}
\expandafter\def\csname plang@main.qwen3.post.piqa.min\endcsname{76.1}
\expandafter\def\csname plang@main.qwen3.post.piqa.max\endcsname{76.3}
\expandafter\def\csname plang@main.qwen3.post.piqa.range\endcsname{76.1 to 76.3}
\expandafter\def\csname plang@main.qwen3.winog.min\endcsname{63.6}
\expandafter\def\csname plang@main.qwen3.winog.max\endcsname{64.4}
\expandafter\def\csname plang@main.qwen3.winog.range\endcsname{63.6 to 64.4}
\expandafter\def\csname plang@main.qwen3.post.winog.min\endcsname{63.6}
\expandafter\def\csname plang@main.qwen3.post.winog.max\endcsname{63.9}
\expandafter\def\csname plang@main.qwen3.post.winog.range\endcsname{63.6 to 63.9}
\expandafter\def\csname plang@main.qwen3.avg.min\endcsname{67.6}
\expandafter\def\csname plang@main.qwen3.avg.max\endcsname{68.2}
\expandafter\def\csname plang@main.qwen3.avg.range\endcsname{67.6 to 68.2}
\expandafter\def\csname plang@main.qwen3.post.avg.min\endcsname{67.6}
\expandafter\def\csname plang@main.qwen3.post.avg.max\endcsname{67.9}
\expandafter\def\csname plang@main.qwen3.post.avg.range\endcsname{67.6 to 67.9}
\expandafter\def\csname plang@main.smollm2.arc-c.min\endcsname{52.4}
\expandafter\def\csname plang@main.smollm2.arc-c.max\endcsname{53.6}
\expandafter\def\csname plang@main.smollm2.arc-c.range\endcsname{52.4 to 53.6}
\expandafter\def\csname plang@main.smollm2.post.arc-c.min\endcsname{52.4}
\expandafter\def\csname plang@main.smollm2.post.arc-c.max\endcsname{53.0}
\expandafter\def\csname plang@main.smollm2.post.arc-c.range\endcsname{52.4 to 53.0}
\expandafter\def\csname plang@main.smollm2.arc-e.min\endcsname{79.6}
\expandafter\def\csname plang@main.smollm2.arc-e.max\endcsname{80.7}
\expandafter\def\csname plang@main.smollm2.arc-e.range\endcsname{79.6 to 80.7}
\expandafter\def\csname plang@main.smollm2.post.arc-e.min\endcsname{80.5}
\expandafter\def\csname plang@main.smollm2.post.arc-e.max\endcsname{80.7}
\expandafter\def\csname plang@main.smollm2.post.arc-e.range\endcsname{80.5 to 80.7}
\expandafter\def\csname plang@main.smollm2.boolq.min\endcsname{74.3}
\expandafter\def\csname plang@main.smollm2.boolq.max\endcsname{74.9}
\expandafter\def\csname plang@main.smollm2.boolq.range\endcsname{74.3 to 74.9}
\expandafter\def\csname plang@main.smollm2.post.boolq.min\endcsname{74.8}
\expandafter\def\csname plang@main.smollm2.post.boolq.max\endcsname{74.9}
\expandafter\def\csname plang@main.smollm2.post.boolq.range\endcsname{74.8 to 74.9}
\expandafter\def\csname plang@main.smollm2.csqa.min\endcsname{60.2}
\expandafter\def\csname plang@main.smollm2.csqa.max\endcsname{60.5}
\expandafter\def\csname plang@main.smollm2.csqa.range\endcsname{60.2 to 60.5}
\expandafter\def\csname plang@main.smollm2.post.csqa.min\endcsname{60.2}
\expandafter\def\csname plang@main.smollm2.post.csqa.max\endcsname{60.5}
\expandafter\def\csname plang@main.smollm2.post.csqa.range\endcsname{60.2 to 60.5}
\expandafter\def\csname plang@main.smollm2.copa.min\endcsname{83.0}
\expandafter\def\csname plang@main.smollm2.copa.max\endcsname{85.0}
\expandafter\def\csname plang@main.smollm2.copa.range\endcsname{83.0 to 85.0}
\expandafter\def\csname plang@main.smollm2.post.copa.min\endcsname{85.0}
\expandafter\def\csname plang@main.smollm2.post.copa.max\endcsname{85.0}
\expandafter\def\csname plang@main.smollm2.post.copa.range\endcsname{85.0}
\expandafter\def\csname plang@main.smollm2.hellas.min\endcsname{73.1}
\expandafter\def\csname plang@main.smollm2.hellas.max\endcsname{74.1}
\expandafter\def\csname plang@main.smollm2.hellas.range\endcsname{73.1 to 74.1}
\expandafter\def\csname plang@main.smollm2.post.hellas.min\endcsname{73.8}
\expandafter\def\csname plang@main.smollm2.post.hellas.max\endcsname{74.1}
\expandafter\def\csname plang@main.smollm2.post.hellas.range\endcsname{73.8 to 74.1}
\expandafter\def\csname plang@main.smollm2.lambada.min\endcsname{67.7}
\expandafter\def\csname plang@main.smollm2.lambada.max\endcsname{69.8}
\expandafter\def\csname plang@main.smollm2.lambada.range\endcsname{67.7 to 69.8}
\expandafter\def\csname plang@main.smollm2.post.lambada.min\endcsname{69.7}
\expandafter\def\csname plang@main.smollm2.post.lambada.max\endcsname{69.8}
\expandafter\def\csname plang@main.smollm2.post.lambada.range\endcsname{69.7 to 69.8}
\expandafter\def\csname plang@main.smollm2.mmlu.min\endcsname{49.2}
\expandafter\def\csname plang@main.smollm2.mmlu.max\endcsname{50.4}
\expandafter\def\csname plang@main.smollm2.mmlu.range\endcsname{49.2 to 50.4}
\expandafter\def\csname plang@main.smollm2.post.mmlu.min\endcsname{49.2}
\expandafter\def\csname plang@main.smollm2.post.mmlu.max\endcsname{49.3}
\expandafter\def\csname plang@main.smollm2.post.mmlu.range\endcsname{49.2 to 49.3}
\expandafter\def\csname plang@main.smollm2.obqa.min\endcsname{43.6}
\expandafter\def\csname plang@main.smollm2.obqa.max\endcsname{44.6}
\expandafter\def\csname plang@main.smollm2.obqa.range\endcsname{43.6 to 44.6}
\expandafter\def\csname plang@main.smollm2.post.obqa.min\endcsname{43.6}
\expandafter\def\csname plang@main.smollm2.post.obqa.max\endcsname{43.8}
\expandafter\def\csname plang@main.smollm2.post.obqa.range\endcsname{43.6 to 43.8}
\expandafter\def\csname plang@main.smollm2.piqa.min\endcsname{78.7}
\expandafter\def\csname plang@main.smollm2.piqa.max\endcsname{78.9}
\expandafter\def\csname plang@main.smollm2.piqa.range\endcsname{78.7 to 78.9}
\expandafter\def\csname plang@main.smollm2.post.piqa.min\endcsname{78.7}
\expandafter\def\csname plang@main.smollm2.post.piqa.max\endcsname{78.7}
\expandafter\def\csname plang@main.smollm2.post.piqa.range\endcsname{78.7}
\expandafter\def\csname plang@main.smollm2.winog.min\endcsname{66.1}
\expandafter\def\csname plang@main.smollm2.winog.max\endcsname{67.1}
\expandafter\def\csname plang@main.smollm2.winog.range\endcsname{66.1 to 67.1}
\expandafter\def\csname plang@main.smollm2.post.winog.min\endcsname{67.0}
\expandafter\def\csname plang@main.smollm2.post.winog.max\endcsname{67.1}
\expandafter\def\csname plang@main.smollm2.post.winog.range\endcsname{67.0 to 67.1}
\expandafter\def\csname plang@main.smollm2.avg.min\endcsname{66.5}
\expandafter\def\csname plang@main.smollm2.avg.max\endcsname{67.0}
\expandafter\def\csname plang@main.smollm2.avg.range\endcsname{66.5 to 67.0}
\expandafter\def\csname plang@main.smollm2.post.avg.min\endcsname{66.8}
\expandafter\def\csname plang@main.smollm2.post.avg.max\endcsname{67.0}
\expandafter\def\csname plang@main.smollm2.post.avg.range\endcsname{66.8 to 67.0}
\expandafter\def\csname plang@main.fineweb.arc-c.min\endcsname{48.1}
\expandafter\def\csname plang@main.fineweb.arc-c.max\endcsname{48.5}
\expandafter\def\csname plang@main.fineweb.arc-c.range\endcsname{48.1 to 48.5}
\expandafter\def\csname plang@main.fineweb.post.arc-c.min\endcsname{48.1}
\expandafter\def\csname plang@main.fineweb.post.arc-c.max\endcsname{48.4}
\expandafter\def\csname plang@main.fineweb.post.arc-c.range\endcsname{48.1 to 48.4}
\expandafter\def\csname plang@main.fineweb.arc-e.min\endcsname{76.9}
\expandafter\def\csname plang@main.fineweb.arc-e.max\endcsname{78.5}
\expandafter\def\csname plang@main.fineweb.arc-e.range\endcsname{76.9 to 78.5}
\expandafter\def\csname plang@main.fineweb.post.arc-e.min\endcsname{78.5}
\expandafter\def\csname plang@main.fineweb.post.arc-e.max\endcsname{78.5}
\expandafter\def\csname plang@main.fineweb.post.arc-e.range\endcsname{78.5}
\expandafter\def\csname plang@main.fineweb.boolq.min\endcsname{64.9}
\expandafter\def\csname plang@main.fineweb.boolq.max\endcsname{65.9}
\expandafter\def\csname plang@main.fineweb.boolq.range\endcsname{64.9 to 65.9}
\expandafter\def\csname plang@main.fineweb.post.boolq.min\endcsname{65.9}
\expandafter\def\csname plang@main.fineweb.post.boolq.max\endcsname{65.9}
\expandafter\def\csname plang@main.fineweb.post.boolq.range\endcsname{65.9}
\expandafter\def\csname plang@main.fineweb.csqa.min\endcsname{19.7}
\expandafter\def\csname plang@main.fineweb.csqa.max\endcsname{21.1}
\expandafter\def\csname plang@main.fineweb.csqa.range\endcsname{19.7 to 21.1}
\expandafter\def\csname plang@main.fineweb.post.csqa.min\endcsname{19.7}
\expandafter\def\csname plang@main.fineweb.post.csqa.max\endcsname{19.7}
\expandafter\def\csname plang@main.fineweb.post.csqa.range\endcsname{19.7}
\expandafter\def\csname plang@main.fineweb.copa.min\endcsname{82.0}
\expandafter\def\csname plang@main.fineweb.copa.max\endcsname{83.0}
\expandafter\def\csname plang@main.fineweb.copa.range\endcsname{82.0 to 83.0}
\expandafter\def\csname plang@main.fineweb.post.copa.min\endcsname{83.0}
\expandafter\def\csname plang@main.fineweb.post.copa.max\endcsname{83.0}
\expandafter\def\csname plang@main.fineweb.post.copa.range\endcsname{83.0}
\expandafter\def\csname plang@main.fineweb.hellas.min\endcsname{67.1}
\expandafter\def\csname plang@main.fineweb.hellas.max\endcsname{67.8}
\expandafter\def\csname plang@main.fineweb.hellas.range\endcsname{67.1 to 67.8}
\expandafter\def\csname plang@main.fineweb.post.hellas.min\endcsname{67.6}
\expandafter\def\csname plang@main.fineweb.post.hellas.max\endcsname{67.8}
\expandafter\def\csname plang@main.fineweb.post.hellas.range\endcsname{67.6 to 67.8}
\expandafter\def\csname plang@main.fineweb.lambada.min\endcsname{55.7}
\expandafter\def\csname plang@main.fineweb.lambada.max\endcsname{59.3}
\expandafter\def\csname plang@main.fineweb.lambada.range\endcsname{55.7 to 59.3}
\expandafter\def\csname plang@main.fineweb.post.lambada.min\endcsname{59.2}
\expandafter\def\csname plang@main.fineweb.post.lambada.max\endcsname{59.3}
\expandafter\def\csname plang@main.fineweb.post.lambada.range\endcsname{59.2 to 59.3}
\expandafter\def\csname plang@main.fineweb.mmlu.min\endcsname{26.1}
\expandafter\def\csname plang@main.fineweb.mmlu.max\endcsname{27.0}
\expandafter\def\csname plang@main.fineweb.mmlu.range\endcsname{26.1 to 27.0}
\expandafter\def\csname plang@main.fineweb.post.mmlu.min\endcsname{26.9}
\expandafter\def\csname plang@main.fineweb.post.mmlu.max\endcsname{27.0}
\expandafter\def\csname plang@main.fineweb.post.mmlu.range\endcsname{26.9 to 27.0}
\expandafter\def\csname plang@main.fineweb.obqa.min\endcsname{41.8}
\expandafter\def\csname plang@main.fineweb.obqa.max\endcsname{42.4}
\expandafter\def\csname plang@main.fineweb.obqa.range\endcsname{41.8 to 42.4}
\expandafter\def\csname plang@main.fineweb.post.obqa.min\endcsname{41.8}
\expandafter\def\csname plang@main.fineweb.post.obqa.max\endcsname{42.0}
\expandafter\def\csname plang@main.fineweb.post.obqa.range\endcsname{41.8 to 42.0}
\expandafter\def\csname plang@main.fineweb.piqa.min\endcsname{77.0}
\expandafter\def\csname plang@main.fineweb.piqa.max\endcsname{77.1}
\expandafter\def\csname plang@main.fineweb.piqa.range\endcsname{77.0 to 77.1}
\expandafter\def\csname plang@main.fineweb.post.piqa.min\endcsname{77.0}
\expandafter\def\csname plang@main.fineweb.post.piqa.max\endcsname{77.1}
\expandafter\def\csname plang@main.fineweb.post.piqa.range\endcsname{77.0 to 77.1}
\expandafter\def\csname plang@main.fineweb.winog.min\endcsname{62.4}
\expandafter\def\csname plang@main.fineweb.winog.max\endcsname{63.4}
\expandafter\def\csname plang@main.fineweb.winog.range\endcsname{62.4 to 63.4}
\expandafter\def\csname plang@main.fineweb.post.winog.min\endcsname{63.2}
\expandafter\def\csname plang@main.fineweb.post.winog.max\endcsname{63.4}
\expandafter\def\csname plang@main.fineweb.post.winog.range\endcsname{63.2 to 63.4}
\expandafter\def\csname plang@main.fineweb.avg.min\endcsname{56.7}
\expandafter\def\csname plang@main.fineweb.avg.max\endcsname{57.5}
\expandafter\def\csname plang@main.fineweb.avg.range\endcsname{56.7 to 57.5}
\expandafter\def\csname plang@main.fineweb.post.avg.min\endcsname{57.4}
\expandafter\def\csname plang@main.fineweb.post.avg.max\endcsname{57.5}
\expandafter\def\csname plang@main.fineweb.post.avg.range\endcsname{57.4 to 57.5}
\expandafter\def\csname plang@main.nemotron.arc-c.min\endcsname{52.3}
\expandafter\def\csname plang@main.nemotron.arc-c.max\endcsname{52.5}
\expandafter\def\csname plang@main.nemotron.arc-c.range\endcsname{52.3 to 52.5}
\expandafter\def\csname plang@main.nemotron.post.arc-c.min\endcsname{52.3}
\expandafter\def\csname plang@main.nemotron.post.arc-c.max\endcsname{52.5}
\expandafter\def\csname plang@main.nemotron.post.arc-c.range\endcsname{52.3 to 52.5}
\expandafter\def\csname plang@main.nemotron.arc-e.min\endcsname{80.8}
\expandafter\def\csname plang@main.nemotron.arc-e.max\endcsname{80.9}
\expandafter\def\csname plang@main.nemotron.arc-e.range\endcsname{80.8 to 80.9}
\expandafter\def\csname plang@main.nemotron.post.arc-e.min\endcsname{80.8}
\expandafter\def\csname plang@main.nemotron.post.arc-e.max\endcsname{80.9}
\expandafter\def\csname plang@main.nemotron.post.arc-e.range\endcsname{80.8 to 80.9}
\expandafter\def\csname plang@main.nemotron.boolq.min\endcsname{77.4}
\expandafter\def\csname plang@main.nemotron.boolq.max\endcsname{78.4}
\expandafter\def\csname plang@main.nemotron.boolq.range\endcsname{77.4 to 78.4}
\expandafter\def\csname plang@main.nemotron.post.boolq.min\endcsname{78.3}
\expandafter\def\csname plang@main.nemotron.post.boolq.max\endcsname{78.4}
\expandafter\def\csname plang@main.nemotron.post.boolq.range\endcsname{78.3 to 78.4}
\expandafter\def\csname plang@main.nemotron.csqa.min\endcsname{47.8}
\expandafter\def\csname plang@main.nemotron.csqa.max\endcsname{48.6}
\expandafter\def\csname plang@main.nemotron.csqa.range\endcsname{47.8 to 48.6}
\expandafter\def\csname plang@main.nemotron.post.csqa.min\endcsname{47.8}
\expandafter\def\csname plang@main.nemotron.post.csqa.max\endcsname{47.8}
\expandafter\def\csname plang@main.nemotron.post.csqa.range\endcsname{47.8}
\expandafter\def\csname plang@main.nemotron.copa.min\endcsname{84.0}
\expandafter\def\csname plang@main.nemotron.copa.max\endcsname{85.0}
\expandafter\def\csname plang@main.nemotron.copa.range\endcsname{84.0 to 85.0}
\expandafter\def\csname plang@main.nemotron.post.copa.min\endcsname{84.0}
\expandafter\def\csname plang@main.nemotron.post.copa.max\endcsname{84.0}
\expandafter\def\csname plang@main.nemotron.post.copa.range\endcsname{84.0}
\expandafter\def\csname plang@main.nemotron.hellas.min\endcsname{71.5}
\expandafter\def\csname plang@main.nemotron.hellas.max\endcsname{72.8}
\expandafter\def\csname plang@main.nemotron.hellas.range\endcsname{71.5 to 72.8}
\expandafter\def\csname plang@main.nemotron.post.hellas.min\endcsname{72.6}
\expandafter\def\csname plang@main.nemotron.post.hellas.max\endcsname{72.8}
\expandafter\def\csname plang@main.nemotron.post.hellas.range\endcsname{72.6 to 72.8}
\expandafter\def\csname plang@main.nemotron.lambada.min\endcsname{58.0}
\expandafter\def\csname plang@main.nemotron.lambada.max\endcsname{61.4}
\expandafter\def\csname plang@main.nemotron.lambada.range\endcsname{58.0 to 61.4}
\expandafter\def\csname plang@main.nemotron.post.lambada.min\endcsname{61.3}
\expandafter\def\csname plang@main.nemotron.post.lambada.max\endcsname{61.4}
\expandafter\def\csname plang@main.nemotron.post.lambada.range\endcsname{61.3 to 61.4}
\expandafter\def\csname plang@main.nemotron.mmlu.min\endcsname{45.1}
\expandafter\def\csname plang@main.nemotron.mmlu.max\endcsname{46.4}
\expandafter\def\csname plang@main.nemotron.mmlu.range\endcsname{45.1 to 46.4}
\expandafter\def\csname plang@main.nemotron.post.mmlu.min\endcsname{45.1}
\expandafter\def\csname plang@main.nemotron.post.mmlu.max\endcsname{45.1}
\expandafter\def\csname plang@main.nemotron.post.mmlu.range\endcsname{45.1}
\expandafter\def\csname plang@main.nemotron.obqa.min\endcsname{41.8}
\expandafter\def\csname plang@main.nemotron.obqa.max\endcsname{42.0}
\expandafter\def\csname plang@main.nemotron.obqa.range\endcsname{41.8 to 42.0}
\expandafter\def\csname plang@main.nemotron.post.obqa.min\endcsname{41.8}
\expandafter\def\csname plang@main.nemotron.post.obqa.max\endcsname{41.8}
\expandafter\def\csname plang@main.nemotron.post.obqa.range\endcsname{41.8}
\expandafter\def\csname plang@main.nemotron.piqa.min\endcsname{78.7}
\expandafter\def\csname plang@main.nemotron.piqa.max\endcsname{79.1}
\expandafter\def\csname plang@main.nemotron.piqa.range\endcsname{78.7 to 79.1}
\expandafter\def\csname plang@main.nemotron.post.piqa.min\endcsname{79.1}
\expandafter\def\csname plang@main.nemotron.post.piqa.max\endcsname{79.1}
\expandafter\def\csname plang@main.nemotron.post.piqa.range\endcsname{79.1}
\expandafter\def\csname plang@main.nemotron.winog.min\endcsname{65.0}
\expandafter\def\csname plang@main.nemotron.winog.max\endcsname{65.4}
\expandafter\def\csname plang@main.nemotron.winog.range\endcsname{65.0 to 65.4}
\expandafter\def\csname plang@main.nemotron.post.winog.min\endcsname{65.4}
\expandafter\def\csname plang@main.nemotron.post.winog.max\endcsname{65.4}
\expandafter\def\csname plang@main.nemotron.post.winog.range\endcsname{65.4}
\expandafter\def\csname plang@main.nemotron.avg.min\endcsname{64.2}
\expandafter\def\csname plang@main.nemotron.avg.max\endcsname{64.5}
\expandafter\def\csname plang@main.nemotron.avg.range\endcsname{64.2 to 64.5}
\expandafter\def\csname plang@main.nemotron.post.avg.min\endcsname{64.4}
\expandafter\def\csname plang@main.nemotron.post.avg.max\endcsname{64.5}
\expandafter\def\csname plang@main.nemotron.post.avg.range\endcsname{64.4 to 64.5}
\expandafter\def\csname plang@main.nemotron16k.arc-c.min\endcsname{52.0}
\expandafter\def\csname plang@main.nemotron16k.arc-c.max\endcsname{52.0}
\expandafter\def\csname plang@main.nemotron16k.arc-c.range\endcsname{52.0}
\expandafter\def\csname plang@main.nemotron16k.post.arc-c.min\endcsname{52.0}
\expandafter\def\csname plang@main.nemotron16k.post.arc-c.max\endcsname{52.0}
\expandafter\def\csname plang@main.nemotron16k.post.arc-c.range\endcsname{52.0}
\expandafter\def\csname plang@main.nemotron16k.arc-e.min\endcsname{80.0}
\expandafter\def\csname plang@main.nemotron16k.arc-e.max\endcsname{80.7}
\expandafter\def\csname plang@main.nemotron16k.arc-e.range\endcsname{80.0 to 80.7}
\expandafter\def\csname plang@main.nemotron16k.post.arc-e.min\endcsname{80.0}
\expandafter\def\csname plang@main.nemotron16k.post.arc-e.max\endcsname{80.3}
\expandafter\def\csname plang@main.nemotron16k.post.arc-e.range\endcsname{80.0 to 80.3}
\expandafter\def\csname plang@main.nemotron16k.boolq.min\endcsname{77.1}
\expandafter\def\csname plang@main.nemotron16k.boolq.max\endcsname{78.1}
\expandafter\def\csname plang@main.nemotron16k.boolq.range\endcsname{77.1 to 78.1}
\expandafter\def\csname plang@main.nemotron16k.post.boolq.min\endcsname{78.0}
\expandafter\def\csname plang@main.nemotron16k.post.boolq.max\endcsname{78.1}
\expandafter\def\csname plang@main.nemotron16k.post.boolq.range\endcsname{78.0 to 78.1}
\expandafter\def\csname plang@main.nemotron16k.csqa.min\endcsname{50.6}
\expandafter\def\csname plang@main.nemotron16k.csqa.max\endcsname{52.7}
\expandafter\def\csname plang@main.nemotron16k.csqa.range\endcsname{50.6 to 52.7}
\expandafter\def\csname plang@main.nemotron16k.post.csqa.min\endcsname{52.2}
\expandafter\def\csname plang@main.nemotron16k.post.csqa.max\endcsname{52.7}
\expandafter\def\csname plang@main.nemotron16k.post.csqa.range\endcsname{52.2 to 52.7}
\expandafter\def\csname plang@main.nemotron16k.copa.min\endcsname{83.0}
\expandafter\def\csname plang@main.nemotron16k.copa.max\endcsname{83.0}
\expandafter\def\csname plang@main.nemotron16k.copa.range\endcsname{83.0}
\expandafter\def\csname plang@main.nemotron16k.post.copa.min\endcsname{83.0}
\expandafter\def\csname plang@main.nemotron16k.post.copa.max\endcsname{83.0}
\expandafter\def\csname plang@main.nemotron16k.post.copa.range\endcsname{83.0}
\expandafter\def\csname plang@main.nemotron16k.hellas.min\endcsname{70.0}
\expandafter\def\csname plang@main.nemotron16k.hellas.max\endcsname{72.3}
\expandafter\def\csname plang@main.nemotron16k.hellas.range\endcsname{70.0 to 72.3}
\expandafter\def\csname plang@main.nemotron16k.post.hellas.min\endcsname{71.9}
\expandafter\def\csname plang@main.nemotron16k.post.hellas.max\endcsname{72.3}
\expandafter\def\csname plang@main.nemotron16k.post.hellas.range\endcsname{71.9 to 72.3}
\expandafter\def\csname plang@main.nemotron16k.lambada.min\endcsname{60.1}
\expandafter\def\csname plang@main.nemotron16k.lambada.max\endcsname{60.5}
\expandafter\def\csname plang@main.nemotron16k.lambada.range\endcsname{60.1 to 60.5}
\expandafter\def\csname plang@main.nemotron16k.post.lambada.min\endcsname{60.2}
\expandafter\def\csname plang@main.nemotron16k.post.lambada.max\endcsname{60.5}
\expandafter\def\csname plang@main.nemotron16k.post.lambada.range\endcsname{60.2 to 60.5}
\expandafter\def\csname plang@main.nemotron16k.mmlu.min\endcsname{46.5}
\expandafter\def\csname plang@main.nemotron16k.mmlu.max\endcsname{46.8}
\expandafter\def\csname plang@main.nemotron16k.mmlu.range\endcsname{46.5 to 46.8}
\expandafter\def\csname plang@main.nemotron16k.post.mmlu.min\endcsname{46.7}
\expandafter\def\csname plang@main.nemotron16k.post.mmlu.max\endcsname{46.8}
\expandafter\def\csname plang@main.nemotron16k.post.mmlu.range\endcsname{46.7 to 46.8}
\expandafter\def\csname plang@main.nemotron16k.obqa.min\endcsname{41.4}
\expandafter\def\csname plang@main.nemotron16k.obqa.max\endcsname{41.8}
\expandafter\def\csname plang@main.nemotron16k.obqa.range\endcsname{41.4 to 41.8}
\expandafter\def\csname plang@main.nemotron16k.post.obqa.min\endcsname{41.4}
\expandafter\def\csname plang@main.nemotron16k.post.obqa.max\endcsname{41.4}
\expandafter\def\csname plang@main.nemotron16k.post.obqa.range\endcsname{41.4}
\expandafter\def\csname plang@main.nemotron16k.piqa.min\endcsname{78.1}
\expandafter\def\csname plang@main.nemotron16k.piqa.max\endcsname{78.5}
\expandafter\def\csname plang@main.nemotron16k.piqa.range\endcsname{78.1 to 78.5}
\expandafter\def\csname plang@main.nemotron16k.post.piqa.min\endcsname{78.2}
\expandafter\def\csname plang@main.nemotron16k.post.piqa.max\endcsname{78.5}
\expandafter\def\csname plang@main.nemotron16k.post.piqa.range\endcsname{78.2 to 78.5}
\expandafter\def\csname plang@main.nemotron16k.winog.min\endcsname{64.2}
\expandafter\def\csname plang@main.nemotron16k.winog.max\endcsname{64.8}
\expandafter\def\csname plang@main.nemotron16k.winog.range\endcsname{64.2 to 64.8}
\expandafter\def\csname plang@main.nemotron16k.post.winog.min\endcsname{64.2}
\expandafter\def\csname plang@main.nemotron16k.post.winog.max\endcsname{64.8}
\expandafter\def\csname plang@main.nemotron16k.post.winog.range\endcsname{64.2 to 64.8}
\expandafter\def\csname plang@main.nemotron16k.avg.min\endcsname{64.1}
\expandafter\def\csname plang@main.nemotron16k.avg.max\endcsname{64.5}
\expandafter\def\csname plang@main.nemotron16k.avg.range\endcsname{64.1 to 64.5}
\expandafter\def\csname plang@main.nemotron16k.post.avg.min\endcsname{64.4}
\expandafter\def\csname plang@main.nemotron16k.post.avg.max\endcsname{64.5}
\expandafter\def\csname plang@main.nemotron16k.post.avg.range\endcsname{64.4 to 64.5}
\expandafter\def\csname plang@main.dclm16k.arc-c.min\endcsname{41.4}
\expandafter\def\csname plang@main.dclm16k.arc-c.max\endcsname{45.2}
\expandafter\def\csname plang@main.dclm16k.arc-c.range\endcsname{41.4 to 45.2}
\expandafter\def\csname plang@main.dclm16k.post.arc-c.min\endcsname{41.4}
\expandafter\def\csname plang@main.dclm16k.post.arc-c.max\endcsname{41.6}
\expandafter\def\csname plang@main.dclm16k.post.arc-c.range\endcsname{41.4 to 41.6}
\expandafter\def\csname plang@main.dclm16k.arc-e.min\endcsname{73.3}
\expandafter\def\csname plang@main.dclm16k.arc-e.max\endcsname{75.3}
\expandafter\def\csname plang@main.dclm16k.arc-e.range\endcsname{73.3 to 75.3}
\expandafter\def\csname plang@main.dclm16k.post.arc-e.min\endcsname{73.3}
\expandafter\def\csname plang@main.dclm16k.post.arc-e.max\endcsname{73.4}
\expandafter\def\csname plang@main.dclm16k.post.arc-e.range\endcsname{73.3 to 73.4}
\expandafter\def\csname plang@main.dclm16k.boolq.min\endcsname{70.3}
\expandafter\def\csname plang@main.dclm16k.boolq.max\endcsname{72.3}
\expandafter\def\csname plang@main.dclm16k.boolq.range\endcsname{70.3 to 72.3}
\expandafter\def\csname plang@main.dclm16k.post.boolq.min\endcsname{70.3}
\expandafter\def\csname plang@main.dclm16k.post.boolq.max\endcsname{70.5}
\expandafter\def\csname plang@main.dclm16k.post.boolq.range\endcsname{70.3 to 70.5}
\expandafter\def\csname plang@main.dclm16k.csqa.min\endcsname{20.1}
\expandafter\def\csname plang@main.dclm16k.csqa.max\endcsname{20.6}
\expandafter\def\csname plang@main.dclm16k.csqa.range\endcsname{20.1 to 20.6}
\expandafter\def\csname plang@main.dclm16k.post.csqa.min\endcsname{20.1}
\expandafter\def\csname plang@main.dclm16k.post.csqa.max\endcsname{20.6}
\expandafter\def\csname plang@main.dclm16k.post.csqa.range\endcsname{20.1 to 20.6}
\expandafter\def\csname plang@main.dclm16k.copa.min\endcsname{88.0}
\expandafter\def\csname plang@main.dclm16k.copa.max\endcsname{89.0}
\expandafter\def\csname plang@main.dclm16k.copa.range\endcsname{88.0 to 89.0}
\expandafter\def\csname plang@main.dclm16k.post.copa.min\endcsname{88.0}
\expandafter\def\csname plang@main.dclm16k.post.copa.max\endcsname{89.0}
\expandafter\def\csname plang@main.dclm16k.post.copa.range\endcsname{88.0 to 89.0}
\expandafter\def\csname plang@main.dclm16k.hellas.min\endcsname{68.7}
\expandafter\def\csname plang@main.dclm16k.hellas.max\endcsname{71.2}
\expandafter\def\csname plang@main.dclm16k.hellas.range\endcsname{68.7 to 71.2}
\expandafter\def\csname plang@main.dclm16k.post.hellas.min\endcsname{71.1}
\expandafter\def\csname plang@main.dclm16k.post.hellas.max\endcsname{71.2}
\expandafter\def\csname plang@main.dclm16k.post.hellas.range\endcsname{71.1 to 71.2}
\expandafter\def\csname plang@main.dclm16k.lambada.min\endcsname{68.9}
\expandafter\def\csname plang@main.dclm16k.lambada.max\endcsname{69.7}
\expandafter\def\csname plang@main.dclm16k.lambada.range\endcsname{68.9 to 69.7}
\expandafter\def\csname plang@main.dclm16k.post.lambada.min\endcsname{69.5}
\expandafter\def\csname plang@main.dclm16k.post.lambada.max\endcsname{69.7}
\expandafter\def\csname plang@main.dclm16k.post.lambada.range\endcsname{69.5 to 69.7}
\expandafter\def\csname plang@main.dclm16k.mmlu.min\endcsname{23.4}
\expandafter\def\csname plang@main.dclm16k.mmlu.max\endcsname{25.0}
\expandafter\def\csname plang@main.dclm16k.mmlu.range\endcsname{23.4 to 25.0}
\expandafter\def\csname plang@main.dclm16k.post.mmlu.min\endcsname{24.8}
\expandafter\def\csname plang@main.dclm16k.post.mmlu.max\endcsname{25.0}
\expandafter\def\csname plang@main.dclm16k.post.mmlu.range\endcsname{24.8 to 25.0}
\expandafter\def\csname plang@main.dclm16k.obqa.min\endcsname{39.0}
\expandafter\def\csname plang@main.dclm16k.obqa.max\endcsname{39.8}
\expandafter\def\csname plang@main.dclm16k.obqa.range\endcsname{39.0 to 39.8}
\expandafter\def\csname plang@main.dclm16k.post.obqa.min\endcsname{39.0}
\expandafter\def\csname plang@main.dclm16k.post.obqa.max\endcsname{39.2}
\expandafter\def\csname plang@main.dclm16k.post.obqa.range\endcsname{39.0 to 39.2}
\expandafter\def\csname plang@main.dclm16k.piqa.min\endcsname{78.1}
\expandafter\def\csname plang@main.dclm16k.piqa.max\endcsname{78.6}
\expandafter\def\csname plang@main.dclm16k.piqa.range\endcsname{78.1 to 78.6}
\expandafter\def\csname plang@main.dclm16k.post.piqa.min\endcsname{78.5}
\expandafter\def\csname plang@main.dclm16k.post.piqa.max\endcsname{78.6}
\expandafter\def\csname plang@main.dclm16k.post.piqa.range\endcsname{78.5 to 78.6}
\expandafter\def\csname plang@main.dclm16k.winog.min\endcsname{66.1}
\expandafter\def\csname plang@main.dclm16k.winog.max\endcsname{66.2}
\expandafter\def\csname plang@main.dclm16k.winog.range\endcsname{66.1 to 66.2}
\expandafter\def\csname plang@main.dclm16k.post.winog.min\endcsname{66.1}
\expandafter\def\csname plang@main.dclm16k.post.winog.max\endcsname{66.2}
\expandafter\def\csname plang@main.dclm16k.post.winog.range\endcsname{66.1 to 66.2}
\expandafter\def\csname plang@main.dclm16k.avg.min\endcsname{58.5}
\expandafter\def\csname plang@main.dclm16k.avg.max\endcsname{58.8}
\expandafter\def\csname plang@main.dclm16k.avg.range\endcsname{58.5 to 58.8}
\expandafter\def\csname plang@main.dclm16k.post.avg.min\endcsname{58.5}
\expandafter\def\csname plang@main.dclm16k.post.avg.max\endcsname{58.5}
\expandafter\def\csname plang@main.dclm16k.post.avg.range\endcsname{58.5}
\expandafter\def\csname plang@main.mv.all.arc-c.min\endcsname{38.8}
\expandafter\def\csname plang@main.mv.all.arc-c.max\endcsname{41.6}
\expandafter\def\csname plang@main.mv.all.arc-c.range\endcsname{38.8 to 41.6}
\expandafter\def\csname plang@main.mv.all.arc-e.min\endcsname{70.2}
\expandafter\def\csname plang@main.mv.all.arc-e.max\endcsname{71.4}
\expandafter\def\csname plang@main.mv.all.arc-e.range\endcsname{70.2 to 71.4}
\expandafter\def\csname plang@main.mv.all.boolq.min\endcsname{72.6}
\expandafter\def\csname plang@main.mv.all.boolq.max\endcsname{73.5}
\expandafter\def\csname plang@main.mv.all.boolq.range\endcsname{72.6 to 73.5}
\expandafter\def\csname plang@main.mv.all.csqa.min\endcsname{48.8}
\expandafter\def\csname plang@main.mv.all.csqa.max\endcsname{51.4}
\expandafter\def\csname plang@main.mv.all.csqa.range\endcsname{48.8 to 51.4}
\expandafter\def\csname plang@main.mv.all.copa.min\endcsname{67.0}
\expandafter\def\csname plang@main.mv.all.copa.max\endcsname{71.0}
\expandafter\def\csname plang@main.mv.all.copa.range\endcsname{67.0 to 71.0}
\expandafter\def\csname plang@main.mv.all.hellas.min\endcsname{53.1}
\expandafter\def\csname plang@main.mv.all.hellas.max\endcsname{55.8}
\expandafter\def\csname plang@main.mv.all.hellas.range\endcsname{53.1 to 55.8}
\expandafter\def\csname plang@main.mv.all.lambada.min\endcsname{48.1}
\expandafter\def\csname plang@main.mv.all.lambada.max\endcsname{50.2}
\expandafter\def\csname plang@main.mv.all.lambada.range\endcsname{48.1 to 50.2}
\expandafter\def\csname plang@main.mv.all.mmlu.min\endcsname{41.1}
\expandafter\def\csname plang@main.mv.all.mmlu.max\endcsname{42.7}
\expandafter\def\csname plang@main.mv.all.mmlu.range\endcsname{41.1 to 42.7}
\expandafter\def\csname plang@main.mv.all.obqa.min\endcsname{31.8}
\expandafter\def\csname plang@main.mv.all.obqa.max\endcsname{34.4}
\expandafter\def\csname plang@main.mv.all.obqa.range\endcsname{31.8 to 34.4}
\expandafter\def\csname plang@main.mv.all.piqa.min\endcsname{69.7}
\expandafter\def\csname plang@main.mv.all.piqa.max\endcsname{70.4}
\expandafter\def\csname plang@main.mv.all.piqa.range\endcsname{69.7 to 70.4}
\expandafter\def\csname plang@main.mv.all.winog.min\endcsname{57.4}
\expandafter\def\csname plang@main.mv.all.winog.max\endcsname{58.2}
\expandafter\def\csname plang@main.mv.all.winog.range\endcsname{57.4 to 58.2}
\expandafter\def\csname plang@main.mv.all.avg.min\endcsname{55.0}
\expandafter\def\csname plang@main.mv.all.avg.max\endcsname{55.8}
\expandafter\def\csname plang@main.mv.all.avg.range\endcsname{55.0 to 55.8}
\expandafter\def\csname plang@decon.orig.mv.base.arc-c\endcsname{39.6}
\expandafter\def\csname plang@decon.orig.mv.base.arc-e\endcsname{71.3}
\expandafter\def\csname plang@decon.orig.mv.base.boolq\endcsname{75.0}
\expandafter\def\csname plang@decon.orig.mv.base.csqa\endcsname{48.7}
\expandafter\def\csname plang@decon.orig.mv.base.copa\endcsname{73.0}
\expandafter\def\csname plang@decon.orig.mv.base.hellas\endcsname{53.9}
\expandafter\def\csname plang@decon.orig.mv.base.lambada\endcsname{48.2}
\expandafter\def\csname plang@decon.orig.mv.base.mmlu\endcsname{38.0}
\expandafter\def\csname plang@decon.orig.mv.base.obqa\endcsname{35.2}
\expandafter\def\csname plang@decon.orig.mv.base.piqa\endcsname{69.6}
\expandafter\def\csname plang@decon.orig.mv.base.winog\endcsname{58.3}
\expandafter\def\csname plang@decon.orig.mv.base.avg\endcsname{55.5}
\expandafter\def\csname plang@decon.orig.mv.sft.arc-c\endcsname{39.0}
\expandafter\def\csname plang@decon.orig.mv.sft.arc-e\endcsname{70.4}
\expandafter\def\csname plang@decon.orig.mv.sft.boolq\endcsname{74.6}
\expandafter\def\csname plang@decon.orig.mv.sft.csqa\endcsname{46.8}
\expandafter\def\csname plang@decon.orig.mv.sft.copa\endcsname{71.0}
\expandafter\def\csname plang@decon.orig.mv.sft.hellas\endcsname{54.9}
\expandafter\def\csname plang@decon.orig.mv.sft.lambada\endcsname{49.8}
\expandafter\def\csname plang@decon.orig.mv.sft.mmlu\endcsname{39.8}
\expandafter\def\csname plang@decon.orig.mv.sft.obqa\endcsname{35.0}
\expandafter\def\csname plang@decon.orig.mv.sft.piqa\endcsname{70.1}
\expandafter\def\csname plang@decon.orig.mv.sft.winog\endcsname{58.3}
\expandafter\def\csname plang@decon.orig.mv.sft.avg\endcsname{55.4}
\expandafter\def\csname plang@decon.orig.mv.dpo.arc-c\endcsname{39.1}
\expandafter\def\csname plang@decon.orig.mv.dpo.arc-e\endcsname{70.5}
\expandafter\def\csname plang@decon.orig.mv.dpo.boolq\endcsname{74.7}
\expandafter\def\csname plang@decon.orig.mv.dpo.csqa\endcsname{47.0}
\expandafter\def\csname plang@decon.orig.mv.dpo.copa\endcsname{71.0}
\expandafter\def\csname plang@decon.orig.mv.dpo.hellas\endcsname{55.1}
\expandafter\def\csname plang@decon.orig.mv.dpo.lambada\endcsname{49.9}
\expandafter\def\csname plang@decon.orig.mv.dpo.mmlu\endcsname{39.9}
\expandafter\def\csname plang@decon.orig.mv.dpo.obqa\endcsname{35.0}
\expandafter\def\csname plang@decon.orig.mv.dpo.piqa\endcsname{70.1}
\expandafter\def\csname plang@decon.orig.mv.dpo.winog\endcsname{58.3}
\expandafter\def\csname plang@decon.orig.mv.dpo.avg\endcsname{55.5}
\expandafter\def\csname plang@decon.orig.mv16k.base.arc-c\endcsname{39.0}
\expandafter\def\csname plang@decon.orig.mv16k.base.arc-e\endcsname{71.0}
\expandafter\def\csname plang@decon.orig.mv16k.base.boolq\endcsname{74.6}
\expandafter\def\csname plang@decon.orig.mv16k.base.csqa\endcsname{50.1}
\expandafter\def\csname plang@decon.orig.mv16k.base.copa\endcsname{72.0}
\expandafter\def\csname plang@decon.orig.mv16k.base.hellas\endcsname{54.3}
\expandafter\def\csname plang@decon.orig.mv16k.base.lambada\endcsname{48.7}
\expandafter\def\csname plang@decon.orig.mv16k.base.mmlu\endcsname{37.7}
\expandafter\def\csname plang@decon.orig.mv16k.base.obqa\endcsname{35.6}
\expandafter\def\csname plang@decon.orig.mv16k.base.piqa\endcsname{70.8}
\expandafter\def\csname plang@decon.orig.mv16k.base.winog\endcsname{57.7}
\expandafter\def\csname plang@decon.orig.mv16k.base.avg\endcsname{55.6}
\expandafter\def\csname plang@decon.orig.mv16k.sft.arc-c\endcsname{38.8}
\expandafter\def\csname plang@decon.orig.mv16k.sft.arc-e\endcsname{70.5}
\expandafter\def\csname plang@decon.orig.mv16k.sft.boolq\endcsname{74.4}
\expandafter\def\csname plang@decon.orig.mv16k.sft.csqa\endcsname{48.4}
\expandafter\def\csname plang@decon.orig.mv16k.sft.copa\endcsname{72.0}
\expandafter\def\csname plang@decon.orig.mv16k.sft.hellas\endcsname{54.8}
\expandafter\def\csname plang@decon.orig.mv16k.sft.lambada\endcsname{49.6}
\expandafter\def\csname plang@decon.orig.mv16k.sft.mmlu\endcsname{38.0}
\expandafter\def\csname plang@decon.orig.mv16k.sft.obqa\endcsname{34.6}
\expandafter\def\csname plang@decon.orig.mv16k.sft.piqa\endcsname{70.5}
\expandafter\def\csname plang@decon.orig.mv16k.sft.winog\endcsname{58.7}
\expandafter\def\csname plang@decon.orig.mv16k.sft.avg\endcsname{55.5}
\expandafter\def\csname plang@decon.orig.mv16k.dpo.arc-c\endcsname{39.1}
\expandafter\def\csname plang@decon.orig.mv16k.dpo.arc-e\endcsname{70.7}
\expandafter\def\csname plang@decon.orig.mv16k.dpo.boolq\endcsname{74.5}
\expandafter\def\csname plang@decon.orig.mv16k.dpo.csqa\endcsname{48.2}
\expandafter\def\csname plang@decon.orig.mv16k.dpo.copa\endcsname{72.0}
\expandafter\def\csname plang@decon.orig.mv16k.dpo.hellas\endcsname{55.0}
\expandafter\def\csname plang@decon.orig.mv16k.dpo.lambada\endcsname{49.9}
\expandafter\def\csname plang@decon.orig.mv16k.dpo.mmlu\endcsname{38.1}
\expandafter\def\csname plang@decon.orig.mv16k.dpo.obqa\endcsname{35.0}
\expandafter\def\csname plang@decon.orig.mv16k.dpo.piqa\endcsname{70.5}
\expandafter\def\csname plang@decon.orig.mv16k.dpo.winog\endcsname{58.7}
\expandafter\def\csname plang@decon.orig.mv16k.dpo.avg\endcsname{55.6}
\expandafter\def\csname plang@decon.clean.mv.base.arc-c\endcsname{40.3}
\expandafter\def\csname plang@decon.clean.mv.base.arc-e\endcsname{70.9}
\expandafter\def\csname plang@decon.clean.mv.base.boolq\endcsname{73.5}
\expandafter\def\csname plang@decon.clean.mv.base.csqa\endcsname{51.4}
\expandafter\def\csname plang@decon.clean.mv.base.copa\endcsname{71.0}
\expandafter\def\csname plang@decon.clean.mv.base.hellas\endcsname{54.5}
\expandafter\def\csname plang@decon.clean.mv.base.lambada\endcsname{48.1}
\expandafter\def\csname plang@decon.clean.mv.base.mmlu\endcsname{41.9}
\expandafter\def\csname plang@decon.clean.mv.base.obqa\endcsname{34.2}
\expandafter\def\csname plang@decon.clean.mv.base.piqa\endcsname{70.4}
\expandafter\def\csname plang@decon.clean.mv.base.winog\endcsname{57.8}
\expandafter\def\csname plang@decon.clean.mv.base.avg\endcsname{55.8}
\expandafter\def\csname plang@decon.clean.mv.sft.arc-c\endcsname{38.8}
\expandafter\def\csname plang@decon.clean.mv.sft.arc-e\endcsname{70.2}
\expandafter\def\csname plang@decon.clean.mv.sft.boolq\endcsname{73.2}
\expandafter\def\csname plang@decon.clean.mv.sft.csqa\endcsname{49.6}
\expandafter\def\csname plang@decon.clean.mv.sft.copa\endcsname{70.0}
\expandafter\def\csname plang@decon.clean.mv.sft.hellas\endcsname{55.7}
\expandafter\def\csname plang@decon.clean.mv.sft.lambada\endcsname{49.6}
\expandafter\def\csname plang@decon.clean.mv.sft.mmlu\endcsname{42.7}
\expandafter\def\csname plang@decon.clean.mv.sft.obqa\endcsname{34.4}
\expandafter\def\csname plang@decon.clean.mv.sft.piqa\endcsname{70.0}
\expandafter\def\csname plang@decon.clean.mv.sft.winog\endcsname{58.2}
\expandafter\def\csname plang@decon.clean.mv.sft.avg\endcsname{55.7}
\expandafter\def\csname plang@decon.clean.mv.dpo.arc-c\endcsname{38.8}
\expandafter\def\csname plang@decon.clean.mv.dpo.arc-e\endcsname{70.2}
\expandafter\def\csname plang@decon.clean.mv.dpo.boolq\endcsname{73.2}
\expandafter\def\csname plang@decon.clean.mv.dpo.csqa\endcsname{50.0}
\expandafter\def\csname plang@decon.clean.mv.dpo.copa\endcsname{71.0}
\expandafter\def\csname plang@decon.clean.mv.dpo.hellas\endcsname{55.8}
\expandafter\def\csname plang@decon.clean.mv.dpo.lambada\endcsname{49.8}
\expandafter\def\csname plang@decon.clean.mv.dpo.mmlu\endcsname{42.7}
\expandafter\def\csname plang@decon.clean.mv.dpo.obqa\endcsname{34.4}
\expandafter\def\csname plang@decon.clean.mv.dpo.piqa\endcsname{70.0}
\expandafter\def\csname plang@decon.clean.mv.dpo.winog\endcsname{58.2}
\expandafter\def\csname plang@decon.clean.mv.dpo.avg\endcsname{55.8}
\expandafter\def\csname plang@decon.clean.mv16k.base.arc-c\endcsname{41.6}
\expandafter\def\csname plang@decon.clean.mv16k.base.arc-e\endcsname{71.4}
\expandafter\def\csname plang@decon.clean.mv16k.base.boolq\endcsname{72.6}
\expandafter\def\csname plang@decon.clean.mv16k.base.csqa\endcsname{48.8}
\expandafter\def\csname plang@decon.clean.mv16k.base.copa\endcsname{67.0}
\expandafter\def\csname plang@decon.clean.mv16k.base.hellas\endcsname{53.1}
\expandafter\def\csname plang@decon.clean.mv16k.base.lambada\endcsname{49.4}
\expandafter\def\csname plang@decon.clean.mv16k.base.mmlu\endcsname{41.1}
\expandafter\def\csname plang@decon.clean.mv16k.base.obqa\endcsname{31.8}
\expandafter\def\csname plang@decon.clean.mv16k.base.piqa\endcsname{69.7}
\expandafter\def\csname plang@decon.clean.mv16k.base.winog\endcsname{57.9}
\expandafter\def\csname plang@decon.clean.mv16k.base.avg\endcsname{55.0}
\expandafter\def\csname plang@decon.clean.mv16k.sft.arc-c\endcsname{39.2}
\expandafter\def\csname plang@decon.clean.mv16k.sft.arc-e\endcsname{70.2}
\expandafter\def\csname plang@decon.clean.mv16k.sft.boolq\endcsname{72.9}
\expandafter\def\csname plang@decon.clean.mv16k.sft.csqa\endcsname{50.4}
\expandafter\def\csname plang@decon.clean.mv16k.sft.copa\endcsname{69.0}
\expandafter\def\csname plang@decon.clean.mv16k.sft.hellas\endcsname{54.9}
\expandafter\def\csname plang@decon.clean.mv16k.sft.lambada\endcsname{50.0}
\expandafter\def\csname plang@decon.clean.mv16k.sft.mmlu\endcsname{41.9}
\expandafter\def\csname plang@decon.clean.mv16k.sft.obqa\endcsname{34.2}
\expandafter\def\csname plang@decon.clean.mv16k.sft.piqa\endcsname{69.9}
\expandafter\def\csname plang@decon.clean.mv16k.sft.winog\endcsname{57.5}
\expandafter\def\csname plang@decon.clean.mv16k.sft.avg\endcsname{55.5}
\expandafter\def\csname plang@decon.clean.mv16k.dpo.arc-c\endcsname{39.2}
\expandafter\def\csname plang@decon.clean.mv16k.dpo.arc-e\endcsname{70.5}
\expandafter\def\csname plang@decon.clean.mv16k.dpo.boolq\endcsname{72.9}
\expandafter\def\csname plang@decon.clean.mv16k.dpo.csqa\endcsname{50.3}
\expandafter\def\csname plang@decon.clean.mv16k.dpo.copa\endcsname{69.0}
\expandafter\def\csname plang@decon.clean.mv16k.dpo.hellas\endcsname{55.0}
\expandafter\def\csname plang@decon.clean.mv16k.dpo.lambada\endcsname{50.2}
\expandafter\def\csname plang@decon.clean.mv16k.dpo.mmlu\endcsname{42.0}
\expandafter\def\csname plang@decon.clean.mv16k.dpo.obqa\endcsname{34.4}
\expandafter\def\csname plang@decon.clean.mv16k.dpo.piqa\endcsname{69.8}
\expandafter\def\csname plang@decon.clean.mv16k.dpo.winog\endcsname{57.4}
\expandafter\def\csname plang@decon.clean.mv16k.dpo.avg\endcsname{55.5}
\expandafter\def\csname plang@decon.orig.mv.arc-c.min\endcsname{39.0}
\expandafter\def\csname plang@decon.orig.mv.arc-c.max\endcsname{39.6}
\expandafter\def\csname plang@decon.orig.mv.arc-c.range\endcsname{39.0 to 39.6}
\expandafter\def\csname plang@decon.orig.mv.post.arc-c.min\endcsname{39.0}
\expandafter\def\csname plang@decon.orig.mv.post.arc-c.max\endcsname{39.1}
\expandafter\def\csname plang@decon.orig.mv.post.arc-c.range\endcsname{39.0 to 39.1}
\expandafter\def\csname plang@decon.orig.mv.arc-e.min\endcsname{70.4}
\expandafter\def\csname plang@decon.orig.mv.arc-e.max\endcsname{71.3}
\expandafter\def\csname plang@decon.orig.mv.arc-e.range\endcsname{70.4 to 71.3}
\expandafter\def\csname plang@decon.orig.mv.post.arc-e.min\endcsname{70.4}
\expandafter\def\csname plang@decon.orig.mv.post.arc-e.max\endcsname{70.5}
\expandafter\def\csname plang@decon.orig.mv.post.arc-e.range\endcsname{70.4 to 70.5}
\expandafter\def\csname plang@decon.orig.mv.boolq.min\endcsname{74.6}
\expandafter\def\csname plang@decon.orig.mv.boolq.max\endcsname{75.0}
\expandafter\def\csname plang@decon.orig.mv.boolq.range\endcsname{74.6 to 75.0}
\expandafter\def\csname plang@decon.orig.mv.post.boolq.min\endcsname{74.6}
\expandafter\def\csname plang@decon.orig.mv.post.boolq.max\endcsname{74.7}
\expandafter\def\csname plang@decon.orig.mv.post.boolq.range\endcsname{74.6 to 74.7}
\expandafter\def\csname plang@decon.orig.mv.csqa.min\endcsname{46.8}
\expandafter\def\csname plang@decon.orig.mv.csqa.max\endcsname{48.7}
\expandafter\def\csname plang@decon.orig.mv.csqa.range\endcsname{46.8 to 48.7}
\expandafter\def\csname plang@decon.orig.mv.post.csqa.min\endcsname{46.8}
\expandafter\def\csname plang@decon.orig.mv.post.csqa.max\endcsname{47.0}
\expandafter\def\csname plang@decon.orig.mv.post.csqa.range\endcsname{46.8 to 47.0}
\expandafter\def\csname plang@decon.orig.mv.copa.min\endcsname{71.0}
\expandafter\def\csname plang@decon.orig.mv.copa.max\endcsname{73.0}
\expandafter\def\csname plang@decon.orig.mv.copa.range\endcsname{71.0 to 73.0}
\expandafter\def\csname plang@decon.orig.mv.post.copa.min\endcsname{71.0}
\expandafter\def\csname plang@decon.orig.mv.post.copa.max\endcsname{71.0}
\expandafter\def\csname plang@decon.orig.mv.post.copa.range\endcsname{71.0}
\expandafter\def\csname plang@decon.orig.mv.hellas.min\endcsname{53.9}
\expandafter\def\csname plang@decon.orig.mv.hellas.max\endcsname{55.1}
\expandafter\def\csname plang@decon.orig.mv.hellas.range\endcsname{53.9 to 55.1}
\expandafter\def\csname plang@decon.orig.mv.post.hellas.min\endcsname{54.9}
\expandafter\def\csname plang@decon.orig.mv.post.hellas.max\endcsname{55.1}
\expandafter\def\csname plang@decon.orig.mv.post.hellas.range\endcsname{54.9 to 55.1}
\expandafter\def\csname plang@decon.orig.mv.lambada.min\endcsname{48.2}
\expandafter\def\csname plang@decon.orig.mv.lambada.max\endcsname{49.9}
\expandafter\def\csname plang@decon.orig.mv.lambada.range\endcsname{48.2 to 49.9}
\expandafter\def\csname plang@decon.orig.mv.post.lambada.min\endcsname{49.8}
\expandafter\def\csname plang@decon.orig.mv.post.lambada.max\endcsname{49.9}
\expandafter\def\csname plang@decon.orig.mv.post.lambada.range\endcsname{49.8 to 49.9}
\expandafter\def\csname plang@decon.orig.mv.mmlu.min\endcsname{38.0}
\expandafter\def\csname plang@decon.orig.mv.mmlu.max\endcsname{39.9}
\expandafter\def\csname plang@decon.orig.mv.mmlu.range\endcsname{38.0 to 39.9}
\expandafter\def\csname plang@decon.orig.mv.post.mmlu.min\endcsname{39.8}
\expandafter\def\csname plang@decon.orig.mv.post.mmlu.max\endcsname{39.9}
\expandafter\def\csname plang@decon.orig.mv.post.mmlu.range\endcsname{39.8 to 39.9}
\expandafter\def\csname plang@decon.orig.mv.obqa.min\endcsname{35.0}
\expandafter\def\csname plang@decon.orig.mv.obqa.max\endcsname{35.2}
\expandafter\def\csname plang@decon.orig.mv.obqa.range\endcsname{35.0 to 35.2}
\expandafter\def\csname plang@decon.orig.mv.post.obqa.min\endcsname{35.0}
\expandafter\def\csname plang@decon.orig.mv.post.obqa.max\endcsname{35.0}
\expandafter\def\csname plang@decon.orig.mv.post.obqa.range\endcsname{35.0}
\expandafter\def\csname plang@decon.orig.mv.piqa.min\endcsname{69.6}
\expandafter\def\csname plang@decon.orig.mv.piqa.max\endcsname{70.1}
\expandafter\def\csname plang@decon.orig.mv.piqa.range\endcsname{69.6 to 70.1}
\expandafter\def\csname plang@decon.orig.mv.post.piqa.min\endcsname{70.1}
\expandafter\def\csname plang@decon.orig.mv.post.piqa.max\endcsname{70.1}
\expandafter\def\csname plang@decon.orig.mv.post.piqa.range\endcsname{70.1}
\expandafter\def\csname plang@decon.orig.mv.winog.min\endcsname{58.3}
\expandafter\def\csname plang@decon.orig.mv.winog.max\endcsname{58.3}
\expandafter\def\csname plang@decon.orig.mv.winog.range\endcsname{58.3}
\expandafter\def\csname plang@decon.orig.mv.post.winog.min\endcsname{58.3}
\expandafter\def\csname plang@decon.orig.mv.post.winog.max\endcsname{58.3}
\expandafter\def\csname plang@decon.orig.mv.post.winog.range\endcsname{58.3}
\expandafter\def\csname plang@decon.orig.mv.avg.min\endcsname{55.4}
\expandafter\def\csname plang@decon.orig.mv.avg.max\endcsname{55.5}
\expandafter\def\csname plang@decon.orig.mv.avg.range\endcsname{55.4 to 55.5}
\expandafter\def\csname plang@decon.orig.mv.post.avg.min\endcsname{55.4}
\expandafter\def\csname plang@decon.orig.mv.post.avg.max\endcsname{55.5}
\expandafter\def\csname plang@decon.orig.mv.post.avg.range\endcsname{55.4 to 55.5}
\expandafter\def\csname plang@decon.orig.mv16k.arc-c.min\endcsname{38.8}
\expandafter\def\csname plang@decon.orig.mv16k.arc-c.max\endcsname{39.1}
\expandafter\def\csname plang@decon.orig.mv16k.arc-c.range\endcsname{38.8 to 39.1}
\expandafter\def\csname plang@decon.orig.mv16k.post.arc-c.min\endcsname{38.8}
\expandafter\def\csname plang@decon.orig.mv16k.post.arc-c.max\endcsname{39.1}
\expandafter\def\csname plang@decon.orig.mv16k.post.arc-c.range\endcsname{38.8 to 39.1}
\expandafter\def\csname plang@decon.orig.mv16k.arc-e.min\endcsname{70.5}
\expandafter\def\csname plang@decon.orig.mv16k.arc-e.max\endcsname{71.0}
\expandafter\def\csname plang@decon.orig.mv16k.arc-e.range\endcsname{70.5 to 71.0}
\expandafter\def\csname plang@decon.orig.mv16k.post.arc-e.min\endcsname{70.5}
\expandafter\def\csname plang@decon.orig.mv16k.post.arc-e.max\endcsname{70.7}
\expandafter\def\csname plang@decon.orig.mv16k.post.arc-e.range\endcsname{70.5 to 70.7}
\expandafter\def\csname plang@decon.orig.mv16k.boolq.min\endcsname{74.4}
\expandafter\def\csname plang@decon.orig.mv16k.boolq.max\endcsname{74.6}
\expandafter\def\csname plang@decon.orig.mv16k.boolq.range\endcsname{74.4 to 74.6}
\expandafter\def\csname plang@decon.orig.mv16k.post.boolq.min\endcsname{74.4}
\expandafter\def\csname plang@decon.orig.mv16k.post.boolq.max\endcsname{74.5}
\expandafter\def\csname plang@decon.orig.mv16k.post.boolq.range\endcsname{74.4 to 74.5}
\expandafter\def\csname plang@decon.orig.mv16k.csqa.min\endcsname{48.2}
\expandafter\def\csname plang@decon.orig.mv16k.csqa.max\endcsname{50.1}
\expandafter\def\csname plang@decon.orig.mv16k.csqa.range\endcsname{48.2 to 50.1}
\expandafter\def\csname plang@decon.orig.mv16k.post.csqa.min\endcsname{48.2}
\expandafter\def\csname plang@decon.orig.mv16k.post.csqa.max\endcsname{48.4}
\expandafter\def\csname plang@decon.orig.mv16k.post.csqa.range\endcsname{48.2 to 48.4}
\expandafter\def\csname plang@decon.orig.mv16k.copa.min\endcsname{72.0}
\expandafter\def\csname plang@decon.orig.mv16k.copa.max\endcsname{72.0}
\expandafter\def\csname plang@decon.orig.mv16k.copa.range\endcsname{72.0}
\expandafter\def\csname plang@decon.orig.mv16k.post.copa.min\endcsname{72.0}
\expandafter\def\csname plang@decon.orig.mv16k.post.copa.max\endcsname{72.0}
\expandafter\def\csname plang@decon.orig.mv16k.post.copa.range\endcsname{72.0}
\expandafter\def\csname plang@decon.orig.mv16k.hellas.min\endcsname{54.3}
\expandafter\def\csname plang@decon.orig.mv16k.hellas.max\endcsname{55.0}
\expandafter\def\csname plang@decon.orig.mv16k.hellas.range\endcsname{54.3 to 55.0}
\expandafter\def\csname plang@decon.orig.mv16k.post.hellas.min\endcsname{54.8}
\expandafter\def\csname plang@decon.orig.mv16k.post.hellas.max\endcsname{55.0}
\expandafter\def\csname plang@decon.orig.mv16k.post.hellas.range\endcsname{54.8 to 55.0}
\expandafter\def\csname plang@decon.orig.mv16k.lambada.min\endcsname{48.7}
\expandafter\def\csname plang@decon.orig.mv16k.lambada.max\endcsname{49.9}
\expandafter\def\csname plang@decon.orig.mv16k.lambada.range\endcsname{48.7 to 49.9}
\expandafter\def\csname plang@decon.orig.mv16k.post.lambada.min\endcsname{49.6}
\expandafter\def\csname plang@decon.orig.mv16k.post.lambada.max\endcsname{49.9}
\expandafter\def\csname plang@decon.orig.mv16k.post.lambada.range\endcsname{49.6 to 49.9}
\expandafter\def\csname plang@decon.orig.mv16k.mmlu.min\endcsname{37.7}
\expandafter\def\csname plang@decon.orig.mv16k.mmlu.max\endcsname{38.1}
\expandafter\def\csname plang@decon.orig.mv16k.mmlu.range\endcsname{37.7 to 38.1}
\expandafter\def\csname plang@decon.orig.mv16k.post.mmlu.min\endcsname{38.0}
\expandafter\def\csname plang@decon.orig.mv16k.post.mmlu.max\endcsname{38.1}
\expandafter\def\csname plang@decon.orig.mv16k.post.mmlu.range\endcsname{38.0 to 38.1}
\expandafter\def\csname plang@decon.orig.mv16k.obqa.min\endcsname{34.6}
\expandafter\def\csname plang@decon.orig.mv16k.obqa.max\endcsname{35.6}
\expandafter\def\csname plang@decon.orig.mv16k.obqa.range\endcsname{34.6 to 35.6}
\expandafter\def\csname plang@decon.orig.mv16k.post.obqa.min\endcsname{34.6}
\expandafter\def\csname plang@decon.orig.mv16k.post.obqa.max\endcsname{35.0}
\expandafter\def\csname plang@decon.orig.mv16k.post.obqa.range\endcsname{34.6 to 35.0}
\expandafter\def\csname plang@decon.orig.mv16k.piqa.min\endcsname{70.5}
\expandafter\def\csname plang@decon.orig.mv16k.piqa.max\endcsname{70.8}
\expandafter\def\csname plang@decon.orig.mv16k.piqa.range\endcsname{70.5 to 70.8}
\expandafter\def\csname plang@decon.orig.mv16k.post.piqa.min\endcsname{70.5}
\expandafter\def\csname plang@decon.orig.mv16k.post.piqa.max\endcsname{70.5}
\expandafter\def\csname plang@decon.orig.mv16k.post.piqa.range\endcsname{70.5}
\expandafter\def\csname plang@decon.orig.mv16k.winog.min\endcsname{57.7}
\expandafter\def\csname plang@decon.orig.mv16k.winog.max\endcsname{58.7}
\expandafter\def\csname plang@decon.orig.mv16k.winog.range\endcsname{57.7 to 58.7}
\expandafter\def\csname plang@decon.orig.mv16k.post.winog.min\endcsname{58.7}
\expandafter\def\csname plang@decon.orig.mv16k.post.winog.max\endcsname{58.7}
\expandafter\def\csname plang@decon.orig.mv16k.post.winog.range\endcsname{58.7}
\expandafter\def\csname plang@decon.orig.mv16k.avg.min\endcsname{55.5}
\expandafter\def\csname plang@decon.orig.mv16k.avg.max\endcsname{55.6}
\expandafter\def\csname plang@decon.orig.mv16k.avg.range\endcsname{55.5 to 55.6}
\expandafter\def\csname plang@decon.orig.mv16k.post.avg.min\endcsname{55.5}
\expandafter\def\csname plang@decon.orig.mv16k.post.avg.max\endcsname{55.6}
\expandafter\def\csname plang@decon.orig.mv16k.post.avg.range\endcsname{55.5 to 55.6}
\expandafter\def\csname plang@decon.clean.mv.arc-c.min\endcsname{38.8}
\expandafter\def\csname plang@decon.clean.mv.arc-c.max\endcsname{40.3}
\expandafter\def\csname plang@decon.clean.mv.arc-c.range\endcsname{38.8 to 40.3}
\expandafter\def\csname plang@decon.clean.mv.post.arc-c.min\endcsname{38.8}
\expandafter\def\csname plang@decon.clean.mv.post.arc-c.max\endcsname{38.8}
\expandafter\def\csname plang@decon.clean.mv.post.arc-c.range\endcsname{38.8}
\expandafter\def\csname plang@decon.clean.mv.arc-e.min\endcsname{70.2}
\expandafter\def\csname plang@decon.clean.mv.arc-e.max\endcsname{70.9}
\expandafter\def\csname plang@decon.clean.mv.arc-e.range\endcsname{70.2 to 70.9}
\expandafter\def\csname plang@decon.clean.mv.post.arc-e.min\endcsname{70.2}
\expandafter\def\csname plang@decon.clean.mv.post.arc-e.max\endcsname{70.2}
\expandafter\def\csname plang@decon.clean.mv.post.arc-e.range\endcsname{70.2}
\expandafter\def\csname plang@decon.clean.mv.boolq.min\endcsname{73.2}
\expandafter\def\csname plang@decon.clean.mv.boolq.max\endcsname{73.5}
\expandafter\def\csname plang@decon.clean.mv.boolq.range\endcsname{73.2 to 73.5}
\expandafter\def\csname plang@decon.clean.mv.post.boolq.min\endcsname{73.2}
\expandafter\def\csname plang@decon.clean.mv.post.boolq.max\endcsname{73.2}
\expandafter\def\csname plang@decon.clean.mv.post.boolq.range\endcsname{73.2}
\expandafter\def\csname plang@decon.clean.mv.csqa.min\endcsname{49.6}
\expandafter\def\csname plang@decon.clean.mv.csqa.max\endcsname{51.4}
\expandafter\def\csname plang@decon.clean.mv.csqa.range\endcsname{49.6 to 51.4}
\expandafter\def\csname plang@decon.clean.mv.post.csqa.min\endcsname{49.6}
\expandafter\def\csname plang@decon.clean.mv.post.csqa.max\endcsname{50.0}
\expandafter\def\csname plang@decon.clean.mv.post.csqa.range\endcsname{49.6 to 50.0}
\expandafter\def\csname plang@decon.clean.mv.copa.min\endcsname{70.0}
\expandafter\def\csname plang@decon.clean.mv.copa.max\endcsname{71.0}
\expandafter\def\csname plang@decon.clean.mv.copa.range\endcsname{70.0 to 71.0}
\expandafter\def\csname plang@decon.clean.mv.post.copa.min\endcsname{70.0}
\expandafter\def\csname plang@decon.clean.mv.post.copa.max\endcsname{71.0}
\expandafter\def\csname plang@decon.clean.mv.post.copa.range\endcsname{70.0 to 71.0}
\expandafter\def\csname plang@decon.clean.mv.hellas.min\endcsname{54.5}
\expandafter\def\csname plang@decon.clean.mv.hellas.max\endcsname{55.8}
\expandafter\def\csname plang@decon.clean.mv.hellas.range\endcsname{54.5 to 55.8}
\expandafter\def\csname plang@decon.clean.mv.post.hellas.min\endcsname{55.7}
\expandafter\def\csname plang@decon.clean.mv.post.hellas.max\endcsname{55.8}
\expandafter\def\csname plang@decon.clean.mv.post.hellas.range\endcsname{55.7 to 55.8}
\expandafter\def\csname plang@decon.clean.mv.lambada.min\endcsname{48.1}
\expandafter\def\csname plang@decon.clean.mv.lambada.max\endcsname{49.8}
\expandafter\def\csname plang@decon.clean.mv.lambada.range\endcsname{48.1 to 49.8}
\expandafter\def\csname plang@decon.clean.mv.post.lambada.min\endcsname{49.6}
\expandafter\def\csname plang@decon.clean.mv.post.lambada.max\endcsname{49.8}
\expandafter\def\csname plang@decon.clean.mv.post.lambada.range\endcsname{49.6 to 49.8}
\expandafter\def\csname plang@decon.clean.mv.mmlu.min\endcsname{41.9}
\expandafter\def\csname plang@decon.clean.mv.mmlu.max\endcsname{42.7}
\expandafter\def\csname plang@decon.clean.mv.mmlu.range\endcsname{41.9 to 42.7}
\expandafter\def\csname plang@decon.clean.mv.post.mmlu.min\endcsname{42.7}
\expandafter\def\csname plang@decon.clean.mv.post.mmlu.max\endcsname{42.7}
\expandafter\def\csname plang@decon.clean.mv.post.mmlu.range\endcsname{42.7}
\expandafter\def\csname plang@decon.clean.mv.obqa.min\endcsname{34.2}
\expandafter\def\csname plang@decon.clean.mv.obqa.max\endcsname{34.4}
\expandafter\def\csname plang@decon.clean.mv.obqa.range\endcsname{34.2 to 34.4}
\expandafter\def\csname plang@decon.clean.mv.post.obqa.min\endcsname{34.4}
\expandafter\def\csname plang@decon.clean.mv.post.obqa.max\endcsname{34.4}
\expandafter\def\csname plang@decon.clean.mv.post.obqa.range\endcsname{34.4}
\expandafter\def\csname plang@decon.clean.mv.piqa.min\endcsname{70.0}
\expandafter\def\csname plang@decon.clean.mv.piqa.max\endcsname{70.4}
\expandafter\def\csname plang@decon.clean.mv.piqa.range\endcsname{70.0 to 70.4}
\expandafter\def\csname plang@decon.clean.mv.post.piqa.min\endcsname{70.0}
\expandafter\def\csname plang@decon.clean.mv.post.piqa.max\endcsname{70.0}
\expandafter\def\csname plang@decon.clean.mv.post.piqa.range\endcsname{70.0}
\expandafter\def\csname plang@decon.clean.mv.winog.min\endcsname{57.8}
\expandafter\def\csname plang@decon.clean.mv.winog.max\endcsname{58.2}
\expandafter\def\csname plang@decon.clean.mv.winog.range\endcsname{57.8 to 58.2}
\expandafter\def\csname plang@decon.clean.mv.post.winog.min\endcsname{58.2}
\expandafter\def\csname plang@decon.clean.mv.post.winog.max\endcsname{58.2}
\expandafter\def\csname plang@decon.clean.mv.post.winog.range\endcsname{58.2}
\expandafter\def\csname plang@decon.clean.mv.avg.min\endcsname{55.7}
\expandafter\def\csname plang@decon.clean.mv.avg.max\endcsname{55.8}
\expandafter\def\csname plang@decon.clean.mv.avg.range\endcsname{55.7 to 55.8}
\expandafter\def\csname plang@decon.clean.mv.post.avg.min\endcsname{55.7}
\expandafter\def\csname plang@decon.clean.mv.post.avg.max\endcsname{55.8}
\expandafter\def\csname plang@decon.clean.mv.post.avg.range\endcsname{55.7 to 55.8}
\expandafter\def\csname plang@decon.clean.mv16k.arc-c.min\endcsname{39.2}
\expandafter\def\csname plang@decon.clean.mv16k.arc-c.max\endcsname{41.6}
\expandafter\def\csname plang@decon.clean.mv16k.arc-c.range\endcsname{39.2 to 41.6}
\expandafter\def\csname plang@decon.clean.mv16k.post.arc-c.min\endcsname{39.2}
\expandafter\def\csname plang@decon.clean.mv16k.post.arc-c.max\endcsname{39.2}
\expandafter\def\csname plang@decon.clean.mv16k.post.arc-c.range\endcsname{39.2}
\expandafter\def\csname plang@decon.clean.mv16k.arc-e.min\endcsname{70.2}
\expandafter\def\csname plang@decon.clean.mv16k.arc-e.max\endcsname{71.4}
\expandafter\def\csname plang@decon.clean.mv16k.arc-e.range\endcsname{70.2 to 71.4}
\expandafter\def\csname plang@decon.clean.mv16k.post.arc-e.min\endcsname{70.2}
\expandafter\def\csname plang@decon.clean.mv16k.post.arc-e.max\endcsname{70.5}
\expandafter\def\csname plang@decon.clean.mv16k.post.arc-e.range\endcsname{70.2 to 70.5}
\expandafter\def\csname plang@decon.clean.mv16k.boolq.min\endcsname{72.6}
\expandafter\def\csname plang@decon.clean.mv16k.boolq.max\endcsname{72.9}
\expandafter\def\csname plang@decon.clean.mv16k.boolq.range\endcsname{72.6 to 72.9}
\expandafter\def\csname plang@decon.clean.mv16k.post.boolq.min\endcsname{72.9}
\expandafter\def\csname plang@decon.clean.mv16k.post.boolq.max\endcsname{72.9}
\expandafter\def\csname plang@decon.clean.mv16k.post.boolq.range\endcsname{72.9}
\expandafter\def\csname plang@decon.clean.mv16k.csqa.min\endcsname{48.8}
\expandafter\def\csname plang@decon.clean.mv16k.csqa.max\endcsname{50.4}
\expandafter\def\csname plang@decon.clean.mv16k.csqa.range\endcsname{48.8 to 50.4}
\expandafter\def\csname plang@decon.clean.mv16k.post.csqa.min\endcsname{50.3}
\expandafter\def\csname plang@decon.clean.mv16k.post.csqa.max\endcsname{50.4}
\expandafter\def\csname plang@decon.clean.mv16k.post.csqa.range\endcsname{50.3 to 50.4}
\expandafter\def\csname plang@decon.clean.mv16k.copa.min\endcsname{67.0}
\expandafter\def\csname plang@decon.clean.mv16k.copa.max\endcsname{69.0}
\expandafter\def\csname plang@decon.clean.mv16k.copa.range\endcsname{67.0 to 69.0}
\expandafter\def\csname plang@decon.clean.mv16k.post.copa.min\endcsname{69.0}
\expandafter\def\csname plang@decon.clean.mv16k.post.copa.max\endcsname{69.0}
\expandafter\def\csname plang@decon.clean.mv16k.post.copa.range\endcsname{69.0}
\expandafter\def\csname plang@decon.clean.mv16k.hellas.min\endcsname{53.1}
\expandafter\def\csname plang@decon.clean.mv16k.hellas.max\endcsname{55.0}
\expandafter\def\csname plang@decon.clean.mv16k.hellas.range\endcsname{53.1 to 55.0}
\expandafter\def\csname plang@decon.clean.mv16k.post.hellas.min\endcsname{54.9}
\expandafter\def\csname plang@decon.clean.mv16k.post.hellas.max\endcsname{55.0}
\expandafter\def\csname plang@decon.clean.mv16k.post.hellas.range\endcsname{54.9 to 55.0}
\expandafter\def\csname plang@decon.clean.mv16k.lambada.min\endcsname{49.4}
\expandafter\def\csname plang@decon.clean.mv16k.lambada.max\endcsname{50.2}
\expandafter\def\csname plang@decon.clean.mv16k.lambada.range\endcsname{49.4 to 50.2}
\expandafter\def\csname plang@decon.clean.mv16k.post.lambada.min\endcsname{50.0}
\expandafter\def\csname plang@decon.clean.mv16k.post.lambada.max\endcsname{50.2}
\expandafter\def\csname plang@decon.clean.mv16k.post.lambada.range\endcsname{50.0 to 50.2}
\expandafter\def\csname plang@decon.clean.mv16k.mmlu.min\endcsname{41.1}
\expandafter\def\csname plang@decon.clean.mv16k.mmlu.max\endcsname{42.0}
\expandafter\def\csname plang@decon.clean.mv16k.mmlu.range\endcsname{41.1 to 42.0}
\expandafter\def\csname plang@decon.clean.mv16k.post.mmlu.min\endcsname{41.9}
\expandafter\def\csname plang@decon.clean.mv16k.post.mmlu.max\endcsname{42.0}
\expandafter\def\csname plang@decon.clean.mv16k.post.mmlu.range\endcsname{41.9 to 42.0}
\expandafter\def\csname plang@decon.clean.mv16k.obqa.min\endcsname{31.8}
\expandafter\def\csname plang@decon.clean.mv16k.obqa.max\endcsname{34.4}
\expandafter\def\csname plang@decon.clean.mv16k.obqa.range\endcsname{31.8 to 34.4}
\expandafter\def\csname plang@decon.clean.mv16k.post.obqa.min\endcsname{34.2}
\expandafter\def\csname plang@decon.clean.mv16k.post.obqa.max\endcsname{34.4}
\expandafter\def\csname plang@decon.clean.mv16k.post.obqa.range\endcsname{34.2 to 34.4}
\expandafter\def\csname plang@decon.clean.mv16k.piqa.min\endcsname{69.7}
\expandafter\def\csname plang@decon.clean.mv16k.piqa.max\endcsname{69.9}
\expandafter\def\csname plang@decon.clean.mv16k.piqa.range\endcsname{69.7 to 69.9}
\expandafter\def\csname plang@decon.clean.mv16k.post.piqa.min\endcsname{69.8}
\expandafter\def\csname plang@decon.clean.mv16k.post.piqa.max\endcsname{69.9}
\expandafter\def\csname plang@decon.clean.mv16k.post.piqa.range\endcsname{69.8 to 69.9}
\expandafter\def\csname plang@decon.clean.mv16k.winog.min\endcsname{57.4}
\expandafter\def\csname plang@decon.clean.mv16k.winog.max\endcsname{57.9}
\expandafter\def\csname plang@decon.clean.mv16k.winog.range\endcsname{57.4 to 57.9}
\expandafter\def\csname plang@decon.clean.mv16k.post.winog.min\endcsname{57.4}
\expandafter\def\csname plang@decon.clean.mv16k.post.winog.max\endcsname{57.5}
\expandafter\def\csname plang@decon.clean.mv16k.post.winog.range\endcsname{57.4 to 57.5}
\expandafter\def\csname plang@decon.clean.mv16k.avg.min\endcsname{55.0}
\expandafter\def\csname plang@decon.clean.mv16k.avg.max\endcsname{55.5}
\expandafter\def\csname plang@decon.clean.mv16k.avg.range\endcsname{55.0 to 55.5}
\expandafter\def\csname plang@decon.clean.mv16k.post.avg.min\endcsname{55.5}
\expandafter\def\csname plang@decon.clean.mv16k.post.avg.max\endcsname{55.5}
\expandafter\def\csname plang@decon.clean.mv16k.post.avg.range\endcsname{55.5}
\expandafter\def\csname plang@decon.orig.all.arc-c.min\endcsname{38.8}
\expandafter\def\csname plang@decon.orig.all.arc-c.max\endcsname{39.6}
\expandafter\def\csname plang@decon.orig.all.arc-c.range\endcsname{38.8 to 39.6}
\expandafter\def\csname plang@decon.orig.all.arc-e.min\endcsname{70.4}
\expandafter\def\csname plang@decon.orig.all.arc-e.max\endcsname{71.3}
\expandafter\def\csname plang@decon.orig.all.arc-e.range\endcsname{70.4 to 71.3}
\expandafter\def\csname plang@decon.orig.all.boolq.min\endcsname{74.4}
\expandafter\def\csname plang@decon.orig.all.boolq.max\endcsname{75.0}
\expandafter\def\csname plang@decon.orig.all.boolq.range\endcsname{74.4 to 75.0}
\expandafter\def\csname plang@decon.orig.all.csqa.min\endcsname{46.8}
\expandafter\def\csname plang@decon.orig.all.csqa.max\endcsname{50.1}
\expandafter\def\csname plang@decon.orig.all.csqa.range\endcsname{46.8 to 50.1}
\expandafter\def\csname plang@decon.orig.all.copa.min\endcsname{71.0}
\expandafter\def\csname plang@decon.orig.all.copa.max\endcsname{73.0}
\expandafter\def\csname plang@decon.orig.all.copa.range\endcsname{71.0 to 73.0}
\expandafter\def\csname plang@decon.orig.all.hellas.min\endcsname{53.9}
\expandafter\def\csname plang@decon.orig.all.hellas.max\endcsname{55.1}
\expandafter\def\csname plang@decon.orig.all.hellas.range\endcsname{53.9 to 55.1}
\expandafter\def\csname plang@decon.orig.all.lambada.min\endcsname{48.2}
\expandafter\def\csname plang@decon.orig.all.lambada.max\endcsname{49.9}
\expandafter\def\csname plang@decon.orig.all.lambada.range\endcsname{48.2 to 49.9}
\expandafter\def\csname plang@decon.orig.all.mmlu.min\endcsname{37.7}
\expandafter\def\csname plang@decon.orig.all.mmlu.max\endcsname{39.9}
\expandafter\def\csname plang@decon.orig.all.mmlu.range\endcsname{37.7 to 39.9}
\expandafter\def\csname plang@decon.orig.all.obqa.min\endcsname{34.6}
\expandafter\def\csname plang@decon.orig.all.obqa.max\endcsname{35.6}
\expandafter\def\csname plang@decon.orig.all.obqa.range\endcsname{34.6 to 35.6}
\expandafter\def\csname plang@decon.orig.all.piqa.min\endcsname{69.6}
\expandafter\def\csname plang@decon.orig.all.piqa.max\endcsname{70.8}
\expandafter\def\csname plang@decon.orig.all.piqa.range\endcsname{69.6 to 70.8}
\expandafter\def\csname plang@decon.orig.all.winog.min\endcsname{57.7}
\expandafter\def\csname plang@decon.orig.all.winog.max\endcsname{58.7}
\expandafter\def\csname plang@decon.orig.all.winog.range\endcsname{57.7 to 58.7}
\expandafter\def\csname plang@decon.orig.all.avg.min\endcsname{55.4}
\expandafter\def\csname plang@decon.orig.all.avg.max\endcsname{55.6}
\expandafter\def\csname plang@decon.orig.all.avg.range\endcsname{55.4 to 55.6}
\expandafter\def\csname plang@decon.clean.all.arc-c.min\endcsname{38.8}
\expandafter\def\csname plang@decon.clean.all.arc-c.max\endcsname{41.6}
\expandafter\def\csname plang@decon.clean.all.arc-c.range\endcsname{38.8 to 41.6}
\expandafter\def\csname plang@decon.clean.all.arc-e.min\endcsname{70.2}
\expandafter\def\csname plang@decon.clean.all.arc-e.max\endcsname{71.4}
\expandafter\def\csname plang@decon.clean.all.arc-e.range\endcsname{70.2 to 71.4}
\expandafter\def\csname plang@decon.clean.all.boolq.min\endcsname{72.6}
\expandafter\def\csname plang@decon.clean.all.boolq.max\endcsname{73.5}
\expandafter\def\csname plang@decon.clean.all.boolq.range\endcsname{72.6 to 73.5}
\expandafter\def\csname plang@decon.clean.all.csqa.min\endcsname{48.8}
\expandafter\def\csname plang@decon.clean.all.csqa.max\endcsname{51.4}
\expandafter\def\csname plang@decon.clean.all.csqa.range\endcsname{48.8 to 51.4}
\expandafter\def\csname plang@decon.clean.all.copa.min\endcsname{67.0}
\expandafter\def\csname plang@decon.clean.all.copa.max\endcsname{71.0}
\expandafter\def\csname plang@decon.clean.all.copa.range\endcsname{67.0 to 71.0}
\expandafter\def\csname plang@decon.clean.all.hellas.min\endcsname{53.1}
\expandafter\def\csname plang@decon.clean.all.hellas.max\endcsname{55.8}
\expandafter\def\csname plang@decon.clean.all.hellas.range\endcsname{53.1 to 55.8}
\expandafter\def\csname plang@decon.clean.all.lambada.min\endcsname{48.1}
\expandafter\def\csname plang@decon.clean.all.lambada.max\endcsname{50.2}
\expandafter\def\csname plang@decon.clean.all.lambada.range\endcsname{48.1 to 50.2}
\expandafter\def\csname plang@decon.clean.all.mmlu.min\endcsname{41.1}
\expandafter\def\csname plang@decon.clean.all.mmlu.max\endcsname{42.7}
\expandafter\def\csname plang@decon.clean.all.mmlu.range\endcsname{41.1 to 42.7}
\expandafter\def\csname plang@decon.clean.all.obqa.min\endcsname{31.8}
\expandafter\def\csname plang@decon.clean.all.obqa.max\endcsname{34.4}
\expandafter\def\csname plang@decon.clean.all.obqa.range\endcsname{31.8 to 34.4}
\expandafter\def\csname plang@decon.clean.all.piqa.min\endcsname{69.7}
\expandafter\def\csname plang@decon.clean.all.piqa.max\endcsname{70.4}
\expandafter\def\csname plang@decon.clean.all.piqa.range\endcsname{69.7 to 70.4}
\expandafter\def\csname plang@decon.clean.all.winog.min\endcsname{57.4}
\expandafter\def\csname plang@decon.clean.all.winog.max\endcsname{58.2}
\expandafter\def\csname plang@decon.clean.all.winog.range\endcsname{57.4 to 58.2}
\expandafter\def\csname plang@decon.clean.all.avg.min\endcsname{55.0}
\expandafter\def\csname plang@decon.clean.all.avg.max\endcsname{55.8}
\expandafter\def\csname plang@decon.clean.all.avg.range\endcsname{55.0 to 55.8}
\expandafter\def\csname plang@small.bag.base.arc-c\endcsname{32.8}
\expandafter\def\csname plang@small.bag.base.arc-e\endcsname{58.5}
\expandafter\def\csname plang@small.bag.base.boolq\endcsname{60.7}
\expandafter\def\csname plang@small.bag.base.csqa\endcsname{19.6}
\expandafter\def\csname plang@small.bag.base.copa\endcsname{56.0}
\expandafter\def\csname plang@small.bag.base.hellas\endcsname{36.3}
\expandafter\def\csname plang@small.bag.base.lambada\endcsname{29.8}
\expandafter\def\csname plang@small.bag.base.mmlu\endcsname{26.5}
\expandafter\def\csname plang@small.bag.base.obqa\endcsname{30.8}
\expandafter\def\csname plang@small.bag.base.piqa\endcsname{60.9}
\expandafter\def\csname plang@small.bag.base.winog\endcsname{53.3}
\expandafter\def\csname plang@small.bag.base.avg\endcsname{42.3}
\expandafter\def\csname plang@small.bag.sft.arc-c\endcsname{30.5}
\expandafter\def\csname plang@small.bag.sft.arc-e\endcsname{57.5}
\expandafter\def\csname plang@small.bag.sft.boolq\endcsname{61.1}
\expandafter\def\csname plang@small.bag.sft.csqa\endcsname{21.5}
\expandafter\def\csname plang@small.bag.sft.copa\endcsname{61.0}
\expandafter\def\csname plang@small.bag.sft.hellas\endcsname{36.3}
\expandafter\def\csname plang@small.bag.sft.lambada\endcsname{33.0}
\expandafter\def\csname plang@small.bag.sft.mmlu\endcsname{26.2}
\expandafter\def\csname plang@small.bag.sft.obqa\endcsname{31.6}
\expandafter\def\csname plang@small.bag.sft.piqa\endcsname{60.9}
\expandafter\def\csname plang@small.bag.sft.winog\endcsname{54.6}
\expandafter\def\csname plang@small.bag.sft.avg\endcsname{43.1}
\expandafter\def\csname plang@small.bag.dpo.arc-c\endcsname{30.7}
\expandafter\def\csname plang@small.bag.dpo.arc-e\endcsname{57.5}
\expandafter\def\csname plang@small.bag.dpo.boolq\endcsname{61.6}
\expandafter\def\csname plang@small.bag.dpo.csqa\endcsname{21.0}
\expandafter\def\csname plang@small.bag.dpo.copa\endcsname{61.0}
\expandafter\def\csname plang@small.bag.dpo.hellas\endcsname{36.4}
\expandafter\def\csname plang@small.bag.dpo.lambada\endcsname{33.2}
\expandafter\def\csname plang@small.bag.dpo.mmlu\endcsname{26.2}
\expandafter\def\csname plang@small.bag.dpo.obqa\endcsname{31.6}
\expandafter\def\csname plang@small.bag.dpo.piqa\endcsname{60.8}
\expandafter\def\csname plang@small.bag.dpo.winog\endcsname{54.4}
\expandafter\def\csname plang@small.bag.dpo.avg\endcsname{43.1}
\expandafter\def\csname plang@small.bag16k.base.arc-c\endcsname{31.6}
\expandafter\def\csname plang@small.bag16k.base.arc-e\endcsname{57.8}
\expandafter\def\csname plang@small.bag16k.base.boolq\endcsname{57.4}
\expandafter\def\csname plang@small.bag16k.base.csqa\endcsname{20.6}
\expandafter\def\csname plang@small.bag16k.base.copa\endcsname{60.0}
\expandafter\def\csname plang@small.bag16k.base.hellas\endcsname{35.8}
\expandafter\def\csname plang@small.bag16k.base.lambada\endcsname{33.7}
\expandafter\def\csname plang@small.bag16k.base.mmlu\endcsname{26.5}
\expandafter\def\csname plang@small.bag16k.base.obqa\endcsname{31.0}
\expandafter\def\csname plang@small.bag16k.base.piqa\endcsname{61.5}
\expandafter\def\csname plang@small.bag16k.base.winog\endcsname{55.2}
\expandafter\def\csname plang@small.bag16k.base.avg\endcsname{42.8}
\expandafter\def\csname plang@small.bag16k.sft.arc-c\endcsname{30.5}
\expandafter\def\csname plang@small.bag16k.sft.arc-e\endcsname{57.2}
\expandafter\def\csname plang@small.bag16k.sft.boolq\endcsname{63.6}
\expandafter\def\csname plang@small.bag16k.sft.csqa\endcsname{19.7}
\expandafter\def\csname plang@small.bag16k.sft.copa\endcsname{61.0}
\expandafter\def\csname plang@small.bag16k.sft.hellas\endcsname{36.3}
\expandafter\def\csname plang@small.bag16k.sft.lambada\endcsname{33.0}
\expandafter\def\csname plang@small.bag16k.sft.mmlu\endcsname{25.8}
\expandafter\def\csname plang@small.bag16k.sft.obqa\endcsname{31.4}
\expandafter\def\csname plang@small.bag16k.sft.piqa\endcsname{60.9}
\expandafter\def\csname plang@small.bag16k.sft.winog\endcsname{54.4}
\expandafter\def\csname plang@small.bag16k.sft.avg\endcsname{43.1}
\expandafter\def\csname plang@small.bag16k.dpo.arc-c\endcsname{30.5}
\expandafter\def\csname plang@small.bag16k.dpo.arc-e\endcsname{57.2}
\expandafter\def\csname plang@small.bag16k.dpo.boolq\endcsname{63.7}
\expandafter\def\csname plang@small.bag16k.dpo.csqa\endcsname{19.5}
\expandafter\def\csname plang@small.bag16k.dpo.copa\endcsname{61.0}
\expandafter\def\csname plang@small.bag16k.dpo.hellas\endcsname{36.3}
\expandafter\def\csname plang@small.bag16k.dpo.lambada\endcsname{33.4}
\expandafter\def\csname plang@small.bag16k.dpo.mmlu\endcsname{25.8}
\expandafter\def\csname plang@small.bag16k.dpo.obqa\endcsname{31.6}
\expandafter\def\csname plang@small.bag16k.dpo.piqa\endcsname{61.0}
\expandafter\def\csname plang@small.bag16k.dpo.winog\endcsname{54.3}
\expandafter\def\csname plang@small.bag16k.dpo.avg\endcsname{43.1}
\expandafter\def\csname plang@small.mv04.base.arc-c\endcsname{31.7}
\expandafter\def\csname plang@small.mv04.base.arc-e\endcsname{60.6}
\expandafter\def\csname plang@small.mv04.base.boolq\endcsname{59.8}
\expandafter\def\csname plang@small.mv04.base.csqa\endcsname{25.6}
\expandafter\def\csname plang@small.mv04.base.copa\endcsname{63.0}
\expandafter\def\csname plang@small.mv04.base.hellas\endcsname{42.0}
\expandafter\def\csname plang@small.mv04.base.lambada\endcsname{37.6}
\expandafter\def\csname plang@small.mv04.base.mmlu\endcsname{28.4}
\expandafter\def\csname plang@small.mv04.base.obqa\endcsname{30.8}
\expandafter\def\csname plang@small.mv04.base.piqa\endcsname{65.5}
\expandafter\def\csname plang@small.mv04.base.winog\endcsname{53.1}
\expandafter\def\csname plang@small.mv04.base.avg\endcsname{45.3}
\expandafter\def\csname plang@small.mv04.sft.arc-c\endcsname{29.0}
\expandafter\def\csname plang@small.mv04.sft.arc-e\endcsname{58.7}
\expandafter\def\csname plang@small.mv04.sft.boolq\endcsname{50.1}
\expandafter\def\csname plang@small.mv04.sft.csqa\endcsname{24.9}
\expandafter\def\csname plang@small.mv04.sft.copa\endcsname{63.0}
\expandafter\def\csname plang@small.mv04.sft.hellas\endcsname{42.3}
\expandafter\def\csname plang@small.mv04.sft.lambada\endcsname{39.7}
\expandafter\def\csname plang@small.mv04.sft.mmlu\endcsname{28.5}
\expandafter\def\csname plang@small.mv04.sft.obqa\endcsname{30.2}
\expandafter\def\csname plang@small.mv04.sft.piqa\endcsname{65.4}
\expandafter\def\csname plang@small.mv04.sft.winog\endcsname{53.4}
\expandafter\def\csname plang@small.mv04.sft.avg\endcsname{44.1}
\expandafter\def\csname plang@small.mv04.dpo.arc-c\endcsname{29.2}
\expandafter\def\csname plang@small.mv04.dpo.arc-e\endcsname{59.0}
\expandafter\def\csname plang@small.mv04.dpo.boolq\endcsname{50.2}
\expandafter\def\csname plang@small.mv04.dpo.csqa\endcsname{25.6}
\expandafter\def\csname plang@small.mv04.dpo.copa\endcsname{63.0}
\expandafter\def\csname plang@small.mv04.dpo.hellas\endcsname{42.4}
\expandafter\def\csname plang@small.mv04.dpo.lambada\endcsname{39.8}
\expandafter\def\csname plang@small.mv04.dpo.mmlu\endcsname{28.7}
\expandafter\def\csname plang@small.mv04.dpo.obqa\endcsname{30.2}
\expandafter\def\csname plang@small.mv04.dpo.piqa\endcsname{65.5}
\expandafter\def\csname plang@small.mv04.dpo.winog\endcsname{53.9}
\expandafter\def\csname plang@small.mv04.dpo.avg\endcsname{44.3}
\expandafter\def\csname plang@small.mv04-16k.base.arc-c\endcsname{32.0}
\expandafter\def\csname plang@small.mv04-16k.base.arc-e\endcsname{61.1}
\expandafter\def\csname plang@small.mv04-16k.base.boolq\endcsname{57.9}
\expandafter\def\csname plang@small.mv04-16k.base.csqa\endcsname{25.8}
\expandafter\def\csname plang@small.mv04-16k.base.copa\endcsname{63.0}
\expandafter\def\csname plang@small.mv04-16k.base.hellas\endcsname{40.6}
\expandafter\def\csname plang@small.mv04-16k.base.lambada\endcsname{40.6}
\expandafter\def\csname plang@small.mv04-16k.base.mmlu\endcsname{28.4}
\expandafter\def\csname plang@small.mv04-16k.base.obqa\endcsname{31.8}
\expandafter\def\csname plang@small.mv04-16k.base.piqa\endcsname{64.7}
\expandafter\def\csname plang@small.mv04-16k.base.winog\endcsname{53.6}
\expandafter\def\csname plang@small.mv04-16k.base.avg\endcsname{45.4}
\expandafter\def\csname plang@small.mv04-16k.sft.arc-c\endcsname{28.2}
\expandafter\def\csname plang@small.mv04-16k.sft.arc-e\endcsname{58.7}
\expandafter\def\csname plang@small.mv04-16k.sft.boolq\endcsname{53.4}
\expandafter\def\csname plang@small.mv04-16k.sft.csqa\endcsname{25.1}
\expandafter\def\csname plang@small.mv04-16k.sft.copa\endcsname{64.0}
\expandafter\def\csname plang@small.mv04-16k.sft.hellas\endcsname{41.7}
\expandafter\def\csname plang@small.mv04-16k.sft.lambada\endcsname{40.4}
\expandafter\def\csname plang@small.mv04-16k.sft.mmlu\endcsname{28.6}
\expandafter\def\csname plang@small.mv04-16k.sft.obqa\endcsname{30.6}
\expandafter\def\csname plang@small.mv04-16k.sft.piqa\endcsname{64.9}
\expandafter\def\csname plang@small.mv04-16k.sft.winog\endcsname{55.1}
\expandafter\def\csname plang@small.mv04-16k.sft.avg\endcsname{44.6}
\expandafter\def\csname plang@small.mv04-16k.dpo.arc-c\endcsname{28.3}
\expandafter\def\csname plang@small.mv04-16k.dpo.arc-e\endcsname{58.8}
\expandafter\def\csname plang@small.mv04-16k.dpo.boolq\endcsname{53.5}
\expandafter\def\csname plang@small.mv04-16k.dpo.csqa\endcsname{25.1}
\expandafter\def\csname plang@small.mv04-16k.dpo.copa\endcsname{63.0}
\expandafter\def\csname plang@small.mv04-16k.dpo.hellas\endcsname{41.7}
\expandafter\def\csname plang@small.mv04-16k.dpo.lambada\endcsname{40.7}
\expandafter\def\csname plang@small.mv04-16k.dpo.mmlu\endcsname{28.6}
\expandafter\def\csname plang@small.mv04-16k.dpo.obqa\endcsname{30.6}
\expandafter\def\csname plang@small.mv04-16k.dpo.piqa\endcsname{64.6}
\expandafter\def\csname plang@small.mv04-16k.dpo.winog\endcsname{54.9}
\expandafter\def\csname plang@small.mv04-16k.dpo.avg\endcsname{44.5}
\expandafter\def\csname plang@small.bag.arc-c.min\endcsname{30.5}
\expandafter\def\csname plang@small.bag.arc-c.max\endcsname{32.8}
\expandafter\def\csname plang@small.bag.arc-c.range\endcsname{30.5 to 32.8}
\expandafter\def\csname plang@small.bag.post.arc-c.min\endcsname{30.5}
\expandafter\def\csname plang@small.bag.post.arc-c.max\endcsname{30.7}
\expandafter\def\csname plang@small.bag.post.arc-c.range\endcsname{30.5 to 30.7}
\expandafter\def\csname plang@small.bag.arc-e.min\endcsname{57.5}
\expandafter\def\csname plang@small.bag.arc-e.max\endcsname{58.5}
\expandafter\def\csname plang@small.bag.arc-e.range\endcsname{57.5 to 58.5}
\expandafter\def\csname plang@small.bag.post.arc-e.min\endcsname{57.5}
\expandafter\def\csname plang@small.bag.post.arc-e.max\endcsname{57.5}
\expandafter\def\csname plang@small.bag.post.arc-e.range\endcsname{57.5}
\expandafter\def\csname plang@small.bag.boolq.min\endcsname{60.7}
\expandafter\def\csname plang@small.bag.boolq.max\endcsname{61.6}
\expandafter\def\csname plang@small.bag.boolq.range\endcsname{60.7 to 61.6}
\expandafter\def\csname plang@small.bag.post.boolq.min\endcsname{61.1}
\expandafter\def\csname plang@small.bag.post.boolq.max\endcsname{61.6}
\expandafter\def\csname plang@small.bag.post.boolq.range\endcsname{61.1 to 61.6}
\expandafter\def\csname plang@small.bag.csqa.min\endcsname{19.6}
\expandafter\def\csname plang@small.bag.csqa.max\endcsname{21.5}
\expandafter\def\csname plang@small.bag.csqa.range\endcsname{19.6 to 21.5}
\expandafter\def\csname plang@small.bag.post.csqa.min\endcsname{21.0}
\expandafter\def\csname plang@small.bag.post.csqa.max\endcsname{21.5}
\expandafter\def\csname plang@small.bag.post.csqa.range\endcsname{21.0 to 21.5}
\expandafter\def\csname plang@small.bag.copa.min\endcsname{56.0}
\expandafter\def\csname plang@small.bag.copa.max\endcsname{61.0}
\expandafter\def\csname plang@small.bag.copa.range\endcsname{56.0 to 61.0}
\expandafter\def\csname plang@small.bag.post.copa.min\endcsname{61.0}
\expandafter\def\csname plang@small.bag.post.copa.max\endcsname{61.0}
\expandafter\def\csname plang@small.bag.post.copa.range\endcsname{61.0}
\expandafter\def\csname plang@small.bag.hellas.min\endcsname{36.3}
\expandafter\def\csname plang@small.bag.hellas.max\endcsname{36.4}
\expandafter\def\csname plang@small.bag.hellas.range\endcsname{36.3 to 36.4}
\expandafter\def\csname plang@small.bag.post.hellas.min\endcsname{36.3}
\expandafter\def\csname plang@small.bag.post.hellas.max\endcsname{36.4}
\expandafter\def\csname plang@small.bag.post.hellas.range\endcsname{36.3 to 36.4}
\expandafter\def\csname plang@small.bag.lambada.min\endcsname{29.8}
\expandafter\def\csname plang@small.bag.lambada.max\endcsname{33.2}
\expandafter\def\csname plang@small.bag.lambada.range\endcsname{29.8 to 33.2}
\expandafter\def\csname plang@small.bag.post.lambada.min\endcsname{33.0}
\expandafter\def\csname plang@small.bag.post.lambada.max\endcsname{33.2}
\expandafter\def\csname plang@small.bag.post.lambada.range\endcsname{33.0 to 33.2}
\expandafter\def\csname plang@small.bag.mmlu.min\endcsname{26.2}
\expandafter\def\csname plang@small.bag.mmlu.max\endcsname{26.5}
\expandafter\def\csname plang@small.bag.mmlu.range\endcsname{26.2 to 26.5}
\expandafter\def\csname plang@small.bag.post.mmlu.min\endcsname{26.2}
\expandafter\def\csname plang@small.bag.post.mmlu.max\endcsname{26.2}
\expandafter\def\csname plang@small.bag.post.mmlu.range\endcsname{26.2}
\expandafter\def\csname plang@small.bag.obqa.min\endcsname{30.8}
\expandafter\def\csname plang@small.bag.obqa.max\endcsname{31.6}
\expandafter\def\csname plang@small.bag.obqa.range\endcsname{30.8 to 31.6}
\expandafter\def\csname plang@small.bag.post.obqa.min\endcsname{31.6}
\expandafter\def\csname plang@small.bag.post.obqa.max\endcsname{31.6}
\expandafter\def\csname plang@small.bag.post.obqa.range\endcsname{31.6}
\expandafter\def\csname plang@small.bag.piqa.min\endcsname{60.8}
\expandafter\def\csname plang@small.bag.piqa.max\endcsname{60.9}
\expandafter\def\csname plang@small.bag.piqa.range\endcsname{60.8 to 60.9}
\expandafter\def\csname plang@small.bag.post.piqa.min\endcsname{60.8}
\expandafter\def\csname plang@small.bag.post.piqa.max\endcsname{60.9}
\expandafter\def\csname plang@small.bag.post.piqa.range\endcsname{60.8 to 60.9}
\expandafter\def\csname plang@small.bag.winog.min\endcsname{53.3}
\expandafter\def\csname plang@small.bag.winog.max\endcsname{54.6}
\expandafter\def\csname plang@small.bag.winog.range\endcsname{53.3 to 54.6}
\expandafter\def\csname plang@small.bag.post.winog.min\endcsname{54.4}
\expandafter\def\csname plang@small.bag.post.winog.max\endcsname{54.6}
\expandafter\def\csname plang@small.bag.post.winog.range\endcsname{54.4 to 54.6}
\expandafter\def\csname plang@small.bag.avg.min\endcsname{42.3}
\expandafter\def\csname plang@small.bag.avg.max\endcsname{43.1}
\expandafter\def\csname plang@small.bag.avg.range\endcsname{42.3 to 43.1}
\expandafter\def\csname plang@small.bag.post.avg.min\endcsname{43.1}
\expandafter\def\csname plang@small.bag.post.avg.max\endcsname{43.1}
\expandafter\def\csname plang@small.bag.post.avg.range\endcsname{43.1}
\expandafter\def\csname plang@small.bag16k.arc-c.min\endcsname{30.5}
\expandafter\def\csname plang@small.bag16k.arc-c.max\endcsname{31.6}
\expandafter\def\csname plang@small.bag16k.arc-c.range\endcsname{30.5 to 31.6}
\expandafter\def\csname plang@small.bag16k.post.arc-c.min\endcsname{30.5}
\expandafter\def\csname plang@small.bag16k.post.arc-c.max\endcsname{30.5}
\expandafter\def\csname plang@small.bag16k.post.arc-c.range\endcsname{30.5}
\expandafter\def\csname plang@small.bag16k.arc-e.min\endcsname{57.2}
\expandafter\def\csname plang@small.bag16k.arc-e.max\endcsname{57.8}
\expandafter\def\csname plang@small.bag16k.arc-e.range\endcsname{57.2 to 57.8}
\expandafter\def\csname plang@small.bag16k.post.arc-e.min\endcsname{57.2}
\expandafter\def\csname plang@small.bag16k.post.arc-e.max\endcsname{57.2}
\expandafter\def\csname plang@small.bag16k.post.arc-e.range\endcsname{57.2}
\expandafter\def\csname plang@small.bag16k.boolq.min\endcsname{57.4}
\expandafter\def\csname plang@small.bag16k.boolq.max\endcsname{63.7}
\expandafter\def\csname plang@small.bag16k.boolq.range\endcsname{57.4 to 63.7}
\expandafter\def\csname plang@small.bag16k.post.boolq.min\endcsname{63.6}
\expandafter\def\csname plang@small.bag16k.post.boolq.max\endcsname{63.7}
\expandafter\def\csname plang@small.bag16k.post.boolq.range\endcsname{63.6 to 63.7}
\expandafter\def\csname plang@small.bag16k.csqa.min\endcsname{19.5}
\expandafter\def\csname plang@small.bag16k.csqa.max\endcsname{20.6}
\expandafter\def\csname plang@small.bag16k.csqa.range\endcsname{19.5 to 20.6}
\expandafter\def\csname plang@small.bag16k.post.csqa.min\endcsname{19.5}
\expandafter\def\csname plang@small.bag16k.post.csqa.max\endcsname{19.7}
\expandafter\def\csname plang@small.bag16k.post.csqa.range\endcsname{19.5 to 19.7}
\expandafter\def\csname plang@small.bag16k.copa.min\endcsname{60.0}
\expandafter\def\csname plang@small.bag16k.copa.max\endcsname{61.0}
\expandafter\def\csname plang@small.bag16k.copa.range\endcsname{60.0 to 61.0}
\expandafter\def\csname plang@small.bag16k.post.copa.min\endcsname{61.0}
\expandafter\def\csname plang@small.bag16k.post.copa.max\endcsname{61.0}
\expandafter\def\csname plang@small.bag16k.post.copa.range\endcsname{61.0}
\expandafter\def\csname plang@small.bag16k.hellas.min\endcsname{35.8}
\expandafter\def\csname plang@small.bag16k.hellas.max\endcsname{36.3}
\expandafter\def\csname plang@small.bag16k.hellas.range\endcsname{35.8 to 36.3}
\expandafter\def\csname plang@small.bag16k.post.hellas.min\endcsname{36.3}
\expandafter\def\csname plang@small.bag16k.post.hellas.max\endcsname{36.3}
\expandafter\def\csname plang@small.bag16k.post.hellas.range\endcsname{36.3}
\expandafter\def\csname plang@small.bag16k.lambada.min\endcsname{33.0}
\expandafter\def\csname plang@small.bag16k.lambada.max\endcsname{33.7}
\expandafter\def\csname plang@small.bag16k.lambada.range\endcsname{33.0 to 33.7}
\expandafter\def\csname plang@small.bag16k.post.lambada.min\endcsname{33.0}
\expandafter\def\csname plang@small.bag16k.post.lambada.max\endcsname{33.4}
\expandafter\def\csname plang@small.bag16k.post.lambada.range\endcsname{33.0 to 33.4}
\expandafter\def\csname plang@small.bag16k.mmlu.min\endcsname{25.8}
\expandafter\def\csname plang@small.bag16k.mmlu.max\endcsname{26.5}
\expandafter\def\csname plang@small.bag16k.mmlu.range\endcsname{25.8 to 26.5}
\expandafter\def\csname plang@small.bag16k.post.mmlu.min\endcsname{25.8}
\expandafter\def\csname plang@small.bag16k.post.mmlu.max\endcsname{25.8}
\expandafter\def\csname plang@small.bag16k.post.mmlu.range\endcsname{25.8}
\expandafter\def\csname plang@small.bag16k.obqa.min\endcsname{31.0}
\expandafter\def\csname plang@small.bag16k.obqa.max\endcsname{31.6}
\expandafter\def\csname plang@small.bag16k.obqa.range\endcsname{31.0 to 31.6}
\expandafter\def\csname plang@small.bag16k.post.obqa.min\endcsname{31.4}
\expandafter\def\csname plang@small.bag16k.post.obqa.max\endcsname{31.6}
\expandafter\def\csname plang@small.bag16k.post.obqa.range\endcsname{31.4 to 31.6}
\expandafter\def\csname plang@small.bag16k.piqa.min\endcsname{60.9}
\expandafter\def\csname plang@small.bag16k.piqa.max\endcsname{61.5}
\expandafter\def\csname plang@small.bag16k.piqa.range\endcsname{60.9 to 61.5}
\expandafter\def\csname plang@small.bag16k.post.piqa.min\endcsname{60.9}
\expandafter\def\csname plang@small.bag16k.post.piqa.max\endcsname{61.0}
\expandafter\def\csname plang@small.bag16k.post.piqa.range\endcsname{60.9 to 61.0}
\expandafter\def\csname plang@small.bag16k.winog.min\endcsname{54.3}
\expandafter\def\csname plang@small.bag16k.winog.max\endcsname{55.2}
\expandafter\def\csname plang@small.bag16k.winog.range\endcsname{54.3 to 55.2}
\expandafter\def\csname plang@small.bag16k.post.winog.min\endcsname{54.3}
\expandafter\def\csname plang@small.bag16k.post.winog.max\endcsname{54.4}
\expandafter\def\csname plang@small.bag16k.post.winog.range\endcsname{54.3 to 54.4}
\expandafter\def\csname plang@small.bag16k.avg.min\endcsname{42.8}
\expandafter\def\csname plang@small.bag16k.avg.max\endcsname{43.1}
\expandafter\def\csname plang@small.bag16k.avg.range\endcsname{42.8 to 43.1}
\expandafter\def\csname plang@small.bag16k.post.avg.min\endcsname{43.1}
\expandafter\def\csname plang@small.bag16k.post.avg.max\endcsname{43.1}
\expandafter\def\csname plang@small.bag16k.post.avg.range\endcsname{43.1}
\expandafter\def\csname plang@small.mv04.arc-c.min\endcsname{29.0}
\expandafter\def\csname plang@small.mv04.arc-c.max\endcsname{31.7}
\expandafter\def\csname plang@small.mv04.arc-c.range\endcsname{29.0 to 31.7}
\expandafter\def\csname plang@small.mv04.post.arc-c.min\endcsname{29.0}
\expandafter\def\csname plang@small.mv04.post.arc-c.max\endcsname{29.2}
\expandafter\def\csname plang@small.mv04.post.arc-c.range\endcsname{29.0 to 29.2}
\expandafter\def\csname plang@small.mv04.arc-e.min\endcsname{58.7}
\expandafter\def\csname plang@small.mv04.arc-e.max\endcsname{60.6}
\expandafter\def\csname plang@small.mv04.arc-e.range\endcsname{58.7 to 60.6}
\expandafter\def\csname plang@small.mv04.post.arc-e.min\endcsname{58.7}
\expandafter\def\csname plang@small.mv04.post.arc-e.max\endcsname{59.0}
\expandafter\def\csname plang@small.mv04.post.arc-e.range\endcsname{58.7 to 59.0}
\expandafter\def\csname plang@small.mv04.boolq.min\endcsname{50.1}
\expandafter\def\csname plang@small.mv04.boolq.max\endcsname{59.8}
\expandafter\def\csname plang@small.mv04.boolq.range\endcsname{50.1 to 59.8}
\expandafter\def\csname plang@small.mv04.post.boolq.min\endcsname{50.1}
\expandafter\def\csname plang@small.mv04.post.boolq.max\endcsname{50.2}
\expandafter\def\csname plang@small.mv04.post.boolq.range\endcsname{50.1 to 50.2}
\expandafter\def\csname plang@small.mv04.csqa.min\endcsname{24.9}
\expandafter\def\csname plang@small.mv04.csqa.max\endcsname{25.6}
\expandafter\def\csname plang@small.mv04.csqa.range\endcsname{24.9 to 25.6}
\expandafter\def\csname plang@small.mv04.post.csqa.min\endcsname{24.9}
\expandafter\def\csname plang@small.mv04.post.csqa.max\endcsname{25.6}
\expandafter\def\csname plang@small.mv04.post.csqa.range\endcsname{24.9 to 25.6}
\expandafter\def\csname plang@small.mv04.copa.min\endcsname{63.0}
\expandafter\def\csname plang@small.mv04.copa.max\endcsname{63.0}
\expandafter\def\csname plang@small.mv04.copa.range\endcsname{63.0}
\expandafter\def\csname plang@small.mv04.post.copa.min\endcsname{63.0}
\expandafter\def\csname plang@small.mv04.post.copa.max\endcsname{63.0}
\expandafter\def\csname plang@small.mv04.post.copa.range\endcsname{63.0}
\expandafter\def\csname plang@small.mv04.hellas.min\endcsname{42.0}
\expandafter\def\csname plang@small.mv04.hellas.max\endcsname{42.4}
\expandafter\def\csname plang@small.mv04.hellas.range\endcsname{42.0 to 42.4}
\expandafter\def\csname plang@small.mv04.post.hellas.min\endcsname{42.3}
\expandafter\def\csname plang@small.mv04.post.hellas.max\endcsname{42.4}
\expandafter\def\csname plang@small.mv04.post.hellas.range\endcsname{42.3 to 42.4}
\expandafter\def\csname plang@small.mv04.lambada.min\endcsname{37.6}
\expandafter\def\csname plang@small.mv04.lambada.max\endcsname{39.8}
\expandafter\def\csname plang@small.mv04.lambada.range\endcsname{37.6 to 39.8}
\expandafter\def\csname plang@small.mv04.post.lambada.min\endcsname{39.7}
\expandafter\def\csname plang@small.mv04.post.lambada.max\endcsname{39.8}
\expandafter\def\csname plang@small.mv04.post.lambada.range\endcsname{39.7 to 39.8}
\expandafter\def\csname plang@small.mv04.mmlu.min\endcsname{28.4}
\expandafter\def\csname plang@small.mv04.mmlu.max\endcsname{28.7}
\expandafter\def\csname plang@small.mv04.mmlu.range\endcsname{28.4 to 28.7}
\expandafter\def\csname plang@small.mv04.post.mmlu.min\endcsname{28.5}
\expandafter\def\csname plang@small.mv04.post.mmlu.max\endcsname{28.7}
\expandafter\def\csname plang@small.mv04.post.mmlu.range\endcsname{28.5 to 28.7}
\expandafter\def\csname plang@small.mv04.obqa.min\endcsname{30.2}
\expandafter\def\csname plang@small.mv04.obqa.max\endcsname{30.8}
\expandafter\def\csname plang@small.mv04.obqa.range\endcsname{30.2 to 30.8}
\expandafter\def\csname plang@small.mv04.post.obqa.min\endcsname{30.2}
\expandafter\def\csname plang@small.mv04.post.obqa.max\endcsname{30.2}
\expandafter\def\csname plang@small.mv04.post.obqa.range\endcsname{30.2}
\expandafter\def\csname plang@small.mv04.piqa.min\endcsname{65.4}
\expandafter\def\csname plang@small.mv04.piqa.max\endcsname{65.5}
\expandafter\def\csname plang@small.mv04.piqa.range\endcsname{65.4 to 65.5}
\expandafter\def\csname plang@small.mv04.post.piqa.min\endcsname{65.4}
\expandafter\def\csname plang@small.mv04.post.piqa.max\endcsname{65.5}
\expandafter\def\csname plang@small.mv04.post.piqa.range\endcsname{65.4 to 65.5}
\expandafter\def\csname plang@small.mv04.winog.min\endcsname{53.1}
\expandafter\def\csname plang@small.mv04.winog.max\endcsname{53.9}
\expandafter\def\csname plang@small.mv04.winog.range\endcsname{53.1 to 53.9}
\expandafter\def\csname plang@small.mv04.post.winog.min\endcsname{53.4}
\expandafter\def\csname plang@small.mv04.post.winog.max\endcsname{53.9}
\expandafter\def\csname plang@small.mv04.post.winog.range\endcsname{53.4 to 53.9}
\expandafter\def\csname plang@small.mv04.avg.min\endcsname{44.1}
\expandafter\def\csname plang@small.mv04.avg.max\endcsname{45.3}
\expandafter\def\csname plang@small.mv04.avg.range\endcsname{44.1 to 45.3}
\expandafter\def\csname plang@small.mv04.post.avg.min\endcsname{44.1}
\expandafter\def\csname plang@small.mv04.post.avg.max\endcsname{44.3}
\expandafter\def\csname plang@small.mv04.post.avg.range\endcsname{44.1 to 44.3}
\expandafter\def\csname plang@small.mv04-16k.arc-c.min\endcsname{28.2}
\expandafter\def\csname plang@small.mv04-16k.arc-c.max\endcsname{32.0}
\expandafter\def\csname plang@small.mv04-16k.arc-c.range\endcsname{28.2 to 32.0}
\expandafter\def\csname plang@small.mv04-16k.post.arc-c.min\endcsname{28.2}
\expandafter\def\csname plang@small.mv04-16k.post.arc-c.max\endcsname{28.3}
\expandafter\def\csname plang@small.mv04-16k.post.arc-c.range\endcsname{28.2 to 28.3}
\expandafter\def\csname plang@small.mv04-16k.arc-e.min\endcsname{58.7}
\expandafter\def\csname plang@small.mv04-16k.arc-e.max\endcsname{61.1}
\expandafter\def\csname plang@small.mv04-16k.arc-e.range\endcsname{58.7 to 61.1}
\expandafter\def\csname plang@small.mv04-16k.post.arc-e.min\endcsname{58.7}
\expandafter\def\csname plang@small.mv04-16k.post.arc-e.max\endcsname{58.8}
\expandafter\def\csname plang@small.mv04-16k.post.arc-e.range\endcsname{58.7 to 58.8}
\expandafter\def\csname plang@small.mv04-16k.boolq.min\endcsname{53.4}
\expandafter\def\csname plang@small.mv04-16k.boolq.max\endcsname{57.9}
\expandafter\def\csname plang@small.mv04-16k.boolq.range\endcsname{53.4 to 57.9}
\expandafter\def\csname plang@small.mv04-16k.post.boolq.min\endcsname{53.4}
\expandafter\def\csname plang@small.mv04-16k.post.boolq.max\endcsname{53.5}
\expandafter\def\csname plang@small.mv04-16k.post.boolq.range\endcsname{53.4 to 53.5}
\expandafter\def\csname plang@small.mv04-16k.csqa.min\endcsname{25.1}
\expandafter\def\csname plang@small.mv04-16k.csqa.max\endcsname{25.8}
\expandafter\def\csname plang@small.mv04-16k.csqa.range\endcsname{25.1 to 25.8}
\expandafter\def\csname plang@small.mv04-16k.post.csqa.min\endcsname{25.1}
\expandafter\def\csname plang@small.mv04-16k.post.csqa.max\endcsname{25.1}
\expandafter\def\csname plang@small.mv04-16k.post.csqa.range\endcsname{25.1}
\expandafter\def\csname plang@small.mv04-16k.copa.min\endcsname{63.0}
\expandafter\def\csname plang@small.mv04-16k.copa.max\endcsname{64.0}
\expandafter\def\csname plang@small.mv04-16k.copa.range\endcsname{63.0 to 64.0}
\expandafter\def\csname plang@small.mv04-16k.post.copa.min\endcsname{63.0}
\expandafter\def\csname plang@small.mv04-16k.post.copa.max\endcsname{64.0}
\expandafter\def\csname plang@small.mv04-16k.post.copa.range\endcsname{63.0 to 64.0}
\expandafter\def\csname plang@small.mv04-16k.hellas.min\endcsname{40.6}
\expandafter\def\csname plang@small.mv04-16k.hellas.max\endcsname{41.7}
\expandafter\def\csname plang@small.mv04-16k.hellas.range\endcsname{40.6 to 41.7}
\expandafter\def\csname plang@small.mv04-16k.post.hellas.min\endcsname{41.7}
\expandafter\def\csname plang@small.mv04-16k.post.hellas.max\endcsname{41.7}
\expandafter\def\csname plang@small.mv04-16k.post.hellas.range\endcsname{41.7}
\expandafter\def\csname plang@small.mv04-16k.lambada.min\endcsname{40.4}
\expandafter\def\csname plang@small.mv04-16k.lambada.max\endcsname{40.7}
\expandafter\def\csname plang@small.mv04-16k.lambada.range\endcsname{40.4 to 40.7}
\expandafter\def\csname plang@small.mv04-16k.post.lambada.min\endcsname{40.4}
\expandafter\def\csname plang@small.mv04-16k.post.lambada.max\endcsname{40.7}
\expandafter\def\csname plang@small.mv04-16k.post.lambada.range\endcsname{40.4 to 40.7}
\expandafter\def\csname plang@small.mv04-16k.mmlu.min\endcsname{28.4}
\expandafter\def\csname plang@small.mv04-16k.mmlu.max\endcsname{28.6}
\expandafter\def\csname plang@small.mv04-16k.mmlu.range\endcsname{28.4 to 28.6}
\expandafter\def\csname plang@small.mv04-16k.post.mmlu.min\endcsname{28.6}
\expandafter\def\csname plang@small.mv04-16k.post.mmlu.max\endcsname{28.6}
\expandafter\def\csname plang@small.mv04-16k.post.mmlu.range\endcsname{28.6}
\expandafter\def\csname plang@small.mv04-16k.obqa.min\endcsname{30.6}
\expandafter\def\csname plang@small.mv04-16k.obqa.max\endcsname{31.8}
\expandafter\def\csname plang@small.mv04-16k.obqa.range\endcsname{30.6 to 31.8}
\expandafter\def\csname plang@small.mv04-16k.post.obqa.min\endcsname{30.6}
\expandafter\def\csname plang@small.mv04-16k.post.obqa.max\endcsname{30.6}
\expandafter\def\csname plang@small.mv04-16k.post.obqa.range\endcsname{30.6}
\expandafter\def\csname plang@small.mv04-16k.piqa.min\endcsname{64.6}
\expandafter\def\csname plang@small.mv04-16k.piqa.max\endcsname{64.9}
\expandafter\def\csname plang@small.mv04-16k.piqa.range\endcsname{64.6 to 64.9}
\expandafter\def\csname plang@small.mv04-16k.post.piqa.min\endcsname{64.6}
\expandafter\def\csname plang@small.mv04-16k.post.piqa.max\endcsname{64.9}
\expandafter\def\csname plang@small.mv04-16k.post.piqa.range\endcsname{64.6 to 64.9}
\expandafter\def\csname plang@small.mv04-16k.winog.min\endcsname{53.6}
\expandafter\def\csname plang@small.mv04-16k.winog.max\endcsname{55.1}
\expandafter\def\csname plang@small.mv04-16k.winog.range\endcsname{53.6 to 55.1}
\expandafter\def\csname plang@small.mv04-16k.post.winog.min\endcsname{54.9}
\expandafter\def\csname plang@small.mv04-16k.post.winog.max\endcsname{55.1}
\expandafter\def\csname plang@small.mv04-16k.post.winog.range\endcsname{54.9 to 55.1}
\expandafter\def\csname plang@small.mv04-16k.avg.min\endcsname{44.5}
\expandafter\def\csname plang@small.mv04-16k.avg.max\endcsname{45.4}
\expandafter\def\csname plang@small.mv04-16k.avg.range\endcsname{44.5 to 45.4}
\expandafter\def\csname plang@small.mv04-16k.post.avg.min\endcsname{44.5}
\expandafter\def\csname plang@small.mv04-16k.post.avg.max\endcsname{44.6}
\expandafter\def\csname plang@small.mv04-16k.post.avg.range\endcsname{44.5 to 44.6}
\expandafter\def\csname plang@small.bag.all.arc-c.min\endcsname{30.5}
\expandafter\def\csname plang@small.bag.all.arc-c.max\endcsname{32.8}
\expandafter\def\csname plang@small.bag.all.arc-c.range\endcsname{30.5 to 32.8}
\expandafter\def\csname plang@small.bag.all.arc-e.min\endcsname{57.2}
\expandafter\def\csname plang@small.bag.all.arc-e.max\endcsname{58.5}
\expandafter\def\csname plang@small.bag.all.arc-e.range\endcsname{57.2 to 58.5}
\expandafter\def\csname plang@small.bag.all.boolq.min\endcsname{57.4}
\expandafter\def\csname plang@small.bag.all.boolq.max\endcsname{63.7}
\expandafter\def\csname plang@small.bag.all.boolq.range\endcsname{57.4 to 63.7}
\expandafter\def\csname plang@small.bag.all.csqa.min\endcsname{19.5}
\expandafter\def\csname plang@small.bag.all.csqa.max\endcsname{21.5}
\expandafter\def\csname plang@small.bag.all.csqa.range\endcsname{19.5 to 21.5}
\expandafter\def\csname plang@small.bag.all.copa.min\endcsname{56.0}
\expandafter\def\csname plang@small.bag.all.copa.max\endcsname{61.0}
\expandafter\def\csname plang@small.bag.all.copa.range\endcsname{56.0 to 61.0}
\expandafter\def\csname plang@small.bag.all.hellas.min\endcsname{35.8}
\expandafter\def\csname plang@small.bag.all.hellas.max\endcsname{36.4}
\expandafter\def\csname plang@small.bag.all.hellas.range\endcsname{35.8 to 36.4}
\expandafter\def\csname plang@small.bag.all.lambada.min\endcsname{29.8}
\expandafter\def\csname plang@small.bag.all.lambada.max\endcsname{33.7}
\expandafter\def\csname plang@small.bag.all.lambada.range\endcsname{29.8 to 33.7}
\expandafter\def\csname plang@small.bag.all.mmlu.min\endcsname{25.8}
\expandafter\def\csname plang@small.bag.all.mmlu.max\endcsname{26.5}
\expandafter\def\csname plang@small.bag.all.mmlu.range\endcsname{25.8 to 26.5}
\expandafter\def\csname plang@small.bag.all.obqa.min\endcsname{30.8}
\expandafter\def\csname plang@small.bag.all.obqa.max\endcsname{31.6}
\expandafter\def\csname plang@small.bag.all.obqa.range\endcsname{30.8 to 31.6}
\expandafter\def\csname plang@small.bag.all.piqa.min\endcsname{60.8}
\expandafter\def\csname plang@small.bag.all.piqa.max\endcsname{61.5}
\expandafter\def\csname plang@small.bag.all.piqa.range\endcsname{60.8 to 61.5}
\expandafter\def\csname plang@small.bag.all.winog.min\endcsname{53.3}
\expandafter\def\csname plang@small.bag.all.winog.max\endcsname{55.2}
\expandafter\def\csname plang@small.bag.all.winog.range\endcsname{53.3 to 55.2}
\expandafter\def\csname plang@small.bag.all.avg.min\endcsname{42.3}
\expandafter\def\csname plang@small.bag.all.avg.max\endcsname{43.1}
\expandafter\def\csname plang@small.bag.all.avg.range\endcsname{42.3 to 43.1}
\expandafter\def\csname plang@small.mv04.all.arc-c.min\endcsname{28.2}
\expandafter\def\csname plang@small.mv04.all.arc-c.max\endcsname{32.0}
\expandafter\def\csname plang@small.mv04.all.arc-c.range\endcsname{28.2 to 32.0}
\expandafter\def\csname plang@small.mv04.all.arc-e.min\endcsname{58.7}
\expandafter\def\csname plang@small.mv04.all.arc-e.max\endcsname{61.1}
\expandafter\def\csname plang@small.mv04.all.arc-e.range\endcsname{58.7 to 61.1}
\expandafter\def\csname plang@small.mv04.all.boolq.min\endcsname{50.1}
\expandafter\def\csname plang@small.mv04.all.boolq.max\endcsname{59.8}
\expandafter\def\csname plang@small.mv04.all.boolq.range\endcsname{50.1 to 59.8}
\expandafter\def\csname plang@small.mv04.all.csqa.min\endcsname{24.9}
\expandafter\def\csname plang@small.mv04.all.csqa.max\endcsname{25.8}
\expandafter\def\csname plang@small.mv04.all.csqa.range\endcsname{24.9 to 25.8}
\expandafter\def\csname plang@small.mv04.all.copa.min\endcsname{63.0}
\expandafter\def\csname plang@small.mv04.all.copa.max\endcsname{64.0}
\expandafter\def\csname plang@small.mv04.all.copa.range\endcsname{63.0 to 64.0}
\expandafter\def\csname plang@small.mv04.all.hellas.min\endcsname{40.6}
\expandafter\def\csname plang@small.mv04.all.hellas.max\endcsname{42.4}
\expandafter\def\csname plang@small.mv04.all.hellas.range\endcsname{40.6 to 42.4}
\expandafter\def\csname plang@small.mv04.all.lambada.min\endcsname{37.6}
\expandafter\def\csname plang@small.mv04.all.lambada.max\endcsname{40.7}
\expandafter\def\csname plang@small.mv04.all.lambada.range\endcsname{37.6 to 40.7}
\expandafter\def\csname plang@small.mv04.all.mmlu.min\endcsname{28.4}
\expandafter\def\csname plang@small.mv04.all.mmlu.max\endcsname{28.7}
\expandafter\def\csname plang@small.mv04.all.mmlu.range\endcsname{28.4 to 28.7}
\expandafter\def\csname plang@small.mv04.all.obqa.min\endcsname{30.2}
\expandafter\def\csname plang@small.mv04.all.obqa.max\endcsname{31.8}
\expandafter\def\csname plang@small.mv04.all.obqa.range\endcsname{30.2 to 31.8}
\expandafter\def\csname plang@small.mv04.all.piqa.min\endcsname{64.6}
\expandafter\def\csname plang@small.mv04.all.piqa.max\endcsname{65.5}
\expandafter\def\csname plang@small.mv04.all.piqa.range\endcsname{64.6 to 65.5}
\expandafter\def\csname plang@small.mv04.all.winog.min\endcsname{53.1}
\expandafter\def\csname plang@small.mv04.all.winog.max\endcsname{55.1}
\expandafter\def\csname plang@small.mv04.all.winog.range\endcsname{53.1 to 55.1}
\expandafter\def\csname plang@small.mv04.all.avg.min\endcsname{44.1}
\expandafter\def\csname plang@small.mv04.all.avg.max\endcsname{45.4}
\expandafter\def\csname plang@small.mv04.all.avg.range\endcsname{44.1 to 45.4}
\expandafter\def\csname plang@phase2.mv16k.sft-ot3.arc-c\endcsname{39.3}
\expandafter\def\csname plang@phase2.mv16k.sft-ot3.arc-e\endcsname{70.3}
\expandafter\def\csname plang@phase2.mv16k.sft-ot3.boolq\endcsname{73.5}
\expandafter\def\csname plang@phase2.mv16k.sft-ot3.csqa\endcsname{49.6}
\expandafter\def\csname plang@phase2.mv16k.sft-ot3.copa\endcsname{71.0}
\expandafter\def\csname plang@phase2.mv16k.sft-ot3.hellas\endcsname{55.2}
\expandafter\def\csname plang@phase2.mv16k.sft-ot3.lambada\endcsname{49.0}
\expandafter\def\csname plang@phase2.mv16k.sft-ot3.mmlu\endcsname{41.3}
\expandafter\def\csname plang@phase2.mv16k.sft-ot3.obqa\endcsname{34.4}
\expandafter\def\csname plang@phase2.mv16k.sft-ot3.piqa\endcsname{70.1}
\expandafter\def\csname plang@phase2.mv16k.sft-ot3.winog\endcsname{58.6}
\expandafter\def\csname plang@phase2.mv16k.sft-ot3.avg\endcsname{55.7}
\expandafter\def\csname plang@phase2.mv16k.dpo-ot3.arc-c\endcsname{39.7}
\expandafter\def\csname plang@phase2.mv16k.dpo-ot3.arc-e\endcsname{70.0}
\expandafter\def\csname plang@phase2.mv16k.dpo-ot3.boolq\endcsname{73.3}
\expandafter\def\csname plang@phase2.mv16k.dpo-ot3.csqa\endcsname{50.4}
\expandafter\def\csname plang@phase2.mv16k.dpo-ot3.copa\endcsname{71.0}
\expandafter\def\csname plang@phase2.mv16k.dpo-ot3.hellas\endcsname{55.5}
\expandafter\def\csname plang@phase2.mv16k.dpo-ot3.lambada\endcsname{48.9}
\expandafter\def\csname plang@phase2.mv16k.dpo-ot3.mmlu\endcsname{41.3}
\expandafter\def\csname plang@phase2.mv16k.dpo-ot3.obqa\endcsname{33.8}
\expandafter\def\csname plang@phase2.mv16k.dpo-ot3.piqa\endcsname{70.4}
\expandafter\def\csname plang@phase2.mv16k.dpo-ot3.winog\endcsname{58.9}
\expandafter\def\csname plang@phase2.mv16k.dpo-ot3.avg\endcsname{55.7}
\expandafter\def\csname plang@phase2.mv16k.ot3.arc-c\endcsname{42.5}
\expandafter\def\csname plang@phase2.mv16k.ot3.arc-e\endcsname{70.9}
\expandafter\def\csname plang@phase2.mv16k.ot3.boolq\endcsname{74.5}
\expandafter\def\csname plang@phase2.mv16k.ot3.csqa\endcsname{49.1}
\expandafter\def\csname plang@phase2.mv16k.ot3.copa\endcsname{69.0}
\expandafter\def\csname plang@phase2.mv16k.ot3.hellas\endcsname{54.1}
\expandafter\def\csname plang@phase2.mv16k.ot3.lambada\endcsname{48.7}
\expandafter\def\csname plang@phase2.mv16k.ot3.mmlu\endcsname{41.3}
\expandafter\def\csname plang@phase2.mv16k.ot3.obqa\endcsname{33.2}
\expandafter\def\csname plang@phase2.mv16k.ot3.piqa\endcsname{70.1}
\expandafter\def\csname plang@phase2.mv16k.ot3.winog\endcsname{58.6}
\expandafter\def\csname plang@phase2.mv16k.ot3.avg\endcsname{55.6}
\expandafter\def\csname plang@phase2.comma16k.sft-ot3.arc-c\endcsname{38.0}
\expandafter\def\csname plang@phase2.comma16k.sft-ot3.arc-e\endcsname{66.5}
\expandafter\def\csname plang@phase2.comma16k.sft-ot3.boolq\endcsname{66.1}
\expandafter\def\csname plang@phase2.comma16k.sft-ot3.csqa\endcsname{21.6}
\expandafter\def\csname plang@phase2.comma16k.sft-ot3.copa\endcsname{71.0}
\expandafter\def\csname plang@phase2.comma16k.sft-ot3.hellas\endcsname{53.8}
\expandafter\def\csname plang@phase2.comma16k.sft-ot3.lambada\endcsname{53.7}
\expandafter\def\csname plang@phase2.comma16k.sft-ot3.mmlu\endcsname{27.6}
\expandafter\def\csname plang@phase2.comma16k.sft-ot3.obqa\endcsname{33.8}
\expandafter\def\csname plang@phase2.comma16k.sft-ot3.piqa\endcsname{71.4}
\expandafter\def\csname plang@phase2.comma16k.sft-ot3.winog\endcsname{60.9}
\expandafter\def\csname plang@phase2.comma16k.sft-ot3.avg\endcsname{51.3}
\expandafter\def\csname plang@phase2.comma16k.dpo-ot3.arc-c\endcsname{36.0}
\expandafter\def\csname plang@phase2.comma16k.dpo-ot3.arc-e\endcsname{65.8}
\expandafter\def\csname plang@phase2.comma16k.dpo-ot3.boolq\endcsname{65.1}
\expandafter\def\csname plang@phase2.comma16k.dpo-ot3.csqa\endcsname{22.0}
\expandafter\def\csname plang@phase2.comma16k.dpo-ot3.copa\endcsname{73.0}
\expandafter\def\csname plang@phase2.comma16k.dpo-ot3.hellas\endcsname{51.1}
\expandafter\def\csname plang@phase2.comma16k.dpo-ot3.lambada\endcsname{49.3}
\expandafter\def\csname plang@phase2.comma16k.dpo-ot3.mmlu\endcsname{27.5}
\expandafter\def\csname plang@phase2.comma16k.dpo-ot3.obqa\endcsname{33.4}
\expandafter\def\csname plang@phase2.comma16k.dpo-ot3.piqa\endcsname{70.1}
\expandafter\def\csname plang@phase2.comma16k.dpo-ot3.winog\endcsname{58.9}
\expandafter\def\csname plang@phase2.comma16k.dpo-ot3.avg\endcsname{50.2}
\expandafter\def\csname plang@phase2.fineweb16k.sft-ot3.arc-c\endcsname{47.4}
\expandafter\def\csname plang@phase2.fineweb16k.sft-ot3.arc-e\endcsname{78.5}
\expandafter\def\csname plang@phase2.fineweb16k.sft-ot3.boolq\endcsname{69.5}
\expandafter\def\csname plang@phase2.fineweb16k.sft-ot3.csqa\endcsname{21.4}
\expandafter\def\csname plang@phase2.fineweb16k.sft-ot3.copa\endcsname{83.0}
\expandafter\def\csname plang@phase2.fineweb16k.sft-ot3.hellas\endcsname{66.7}
\expandafter\def\csname plang@phase2.fineweb16k.sft-ot3.lambada\endcsname{54.0}
\expandafter\def\csname plang@phase2.fineweb16k.sft-ot3.mmlu\endcsname{26.8}
\expandafter\def\csname plang@phase2.fineweb16k.sft-ot3.obqa\endcsname{40.8}
\expandafter\def\csname plang@phase2.fineweb16k.sft-ot3.piqa\endcsname{77.1}
\expandafter\def\csname plang@phase2.fineweb16k.sft-ot3.winog\endcsname{63.2}
\expandafter\def\csname plang@phase2.fineweb16k.sft-ot3.avg\endcsname{57.1}
\expandafter\def\csname plang@phase2.nemotron16k.sft-ot3.arc-c\endcsname{51.6}
\expandafter\def\csname plang@phase2.nemotron16k.sft-ot3.arc-e\endcsname{80.7}
\expandafter\def\csname plang@phase2.nemotron16k.sft-ot3.boolq\endcsname{77.9}
\expandafter\def\csname plang@phase2.nemotron16k.sft-ot3.csqa\endcsname{52.2}
\expandafter\def\csname plang@phase2.nemotron16k.sft-ot3.copa\endcsname{84.0}
\expandafter\def\csname plang@phase2.nemotron16k.sft-ot3.hellas\endcsname{72.0}
\expandafter\def\csname plang@phase2.nemotron16k.sft-ot3.lambada\endcsname{57.2}
\expandafter\def\csname plang@phase2.nemotron16k.sft-ot3.mmlu\endcsname{45.5}
\expandafter\def\csname plang@phase2.nemotron16k.sft-ot3.obqa\endcsname{43.0}
\expandafter\def\csname plang@phase2.nemotron16k.sft-ot3.piqa\endcsname{78.6}
\expandafter\def\csname plang@phase2.nemotron16k.sft-ot3.winog\endcsname{65.4}
\expandafter\def\csname plang@phase2.nemotron16k.sft-ot3.avg\endcsname{64.4}
\expandafter\def\csname plang@phase2.nemotron16k.dpo-ot3.arc-c\endcsname{51.8}
\expandafter\def\csname plang@phase2.nemotron16k.dpo-ot3.arc-e\endcsname{80.7}
\expandafter\def\csname plang@phase2.nemotron16k.dpo-ot3.boolq\endcsname{77.8}
\expandafter\def\csname plang@phase2.nemotron16k.dpo-ot3.csqa\endcsname{51.9}
\expandafter\def\csname plang@phase2.nemotron16k.dpo-ot3.copa\endcsname{84.0}
\expandafter\def\csname plang@phase2.nemotron16k.dpo-ot3.hellas\endcsname{72.0}
\expandafter\def\csname plang@phase2.nemotron16k.dpo-ot3.lambada\endcsname{57.2}
\expandafter\def\csname plang@phase2.nemotron16k.dpo-ot3.mmlu\endcsname{45.5}
\expandafter\def\csname plang@phase2.nemotron16k.dpo-ot3.obqa\endcsname{43.0}
\expandafter\def\csname plang@phase2.nemotron16k.dpo-ot3.piqa\endcsname{78.8}
\expandafter\def\csname plang@phase2.nemotron16k.dpo-ot3.winog\endcsname{65.4}
\expandafter\def\csname plang@phase2.nemotron16k.dpo-ot3.avg\endcsname{64.4}
\expandafter\def\csname plang@phase2.qwen25.sft-ot3.arc-c\endcsname{50.8}
\expandafter\def\csname plang@phase2.qwen25.sft-ot3.arc-e\endcsname{78.1}
\expandafter\def\csname plang@phase2.qwen25.sft-ot3.boolq\endcsname{76.7}
\expandafter\def\csname plang@phase2.qwen25.sft-ot3.csqa\endcsname{72.8}
\expandafter\def\csname plang@phase2.qwen25.sft-ot3.copa\endcsname{84.0}
\expandafter\def\csname plang@phase2.qwen25.sft-ot3.hellas\endcsname{67.3}
\expandafter\def\csname plang@phase2.qwen25.sft-ot3.lambada\endcsname{46.3}
\expandafter\def\csname plang@phase2.qwen25.sft-ot3.mmlu\endcsname{58.8}
\expandafter\def\csname plang@phase2.qwen25.sft-ot3.obqa\endcsname{41.2}
\expandafter\def\csname plang@phase2.qwen25.sft-ot3.piqa\endcsname{76.9}
\expandafter\def\csname plang@phase2.qwen25.sft-ot3.winog\endcsname{63.1}
\expandafter\def\csname plang@phase2.qwen25.sft-ot3.avg\endcsname{65.1}
\expandafter\def\csname plang@phase2.qwen25.dpo-ot3.arc-c\endcsname{50.9}
\expandafter\def\csname plang@phase2.qwen25.dpo-ot3.arc-e\endcsname{78.0}
\expandafter\def\csname plang@phase2.qwen25.dpo-ot3.boolq\endcsname{76.9}
\expandafter\def\csname plang@phase2.qwen25.dpo-ot3.csqa\endcsname{72.6}
\expandafter\def\csname plang@phase2.qwen25.dpo-ot3.copa\endcsname{84.0}
\expandafter\def\csname plang@phase2.qwen25.dpo-ot3.hellas\endcsname{67.5}
\expandafter\def\csname plang@phase2.qwen25.dpo-ot3.lambada\endcsname{46.2}
\expandafter\def\csname plang@phase2.qwen25.dpo-ot3.mmlu\endcsname{58.8}
\expandafter\def\csname plang@phase2.qwen25.dpo-ot3.obqa\endcsname{40.6}
\expandafter\def\csname plang@phase2.qwen25.dpo-ot3.piqa\endcsname{77.0}
\expandafter\def\csname plang@phase2.qwen25.dpo-ot3.winog\endcsname{63.3}
\expandafter\def\csname plang@phase2.qwen25.dpo-ot3.avg\endcsname{65.1}
\expandafter\def\csname plang@phase2.qwen3.sft-ot3.arc-c\endcsname{49.1}
\expandafter\def\csname plang@phase2.qwen3.sft-ot3.arc-e\endcsname{76.1}
\expandafter\def\csname plang@phase2.qwen3.sft-ot3.boolq\endcsname{74.5}
\expandafter\def\csname plang@phase2.qwen3.sft-ot3.csqa\endcsname{65.0}
\expandafter\def\csname plang@phase2.qwen3.sft-ot3.copa\endcsname{81.0}
\expandafter\def\csname plang@phase2.qwen3.sft-ot3.hellas\endcsname{59.3}
\expandafter\def\csname plang@phase2.qwen3.sft-ot3.lambada\endcsname{42.8}
\expandafter\def\csname plang@phase2.qwen3.sft-ot3.mmlu\endcsname{53.0}
\expandafter\def\csname plang@phase2.qwen3.sft-ot3.obqa\endcsname{38.6}
\expandafter\def\csname plang@phase2.qwen3.sft-ot3.piqa\endcsname{74.0}
\expandafter\def\csname plang@phase2.qwen3.sft-ot3.winog\endcsname{60.5}
\expandafter\def\csname plang@phase2.qwen3.sft-ot3.avg\endcsname{61.3}
\expandafter\def\csname plang@phase2.qwen3.dpo-ot3.arc-c\endcsname{49.0}
\expandafter\def\csname plang@phase2.qwen3.dpo-ot3.arc-e\endcsname{75.8}
\expandafter\def\csname plang@phase2.qwen3.dpo-ot3.boolq\endcsname{74.8}
\expandafter\def\csname plang@phase2.qwen3.dpo-ot3.csqa\endcsname{64.5}
\expandafter\def\csname plang@phase2.qwen3.dpo-ot3.copa\endcsname{81.0}
\expandafter\def\csname plang@phase2.qwen3.dpo-ot3.hellas\endcsname{59.5}
\expandafter\def\csname plang@phase2.qwen3.dpo-ot3.lambada\endcsname{43.0}
\expandafter\def\csname plang@phase2.qwen3.dpo-ot3.mmlu\endcsname{53.1}
\expandafter\def\csname plang@phase2.qwen3.dpo-ot3.obqa\endcsname{38.6}
\expandafter\def\csname plang@phase2.qwen3.dpo-ot3.piqa\endcsname{73.6}
\expandafter\def\csname plang@phase2.qwen3.dpo-ot3.winog\endcsname{60.5}
\expandafter\def\csname plang@phase2.qwen3.dpo-ot3.avg\endcsname{61.2}
\expandafter\def\csname plang@phase2.smollm2-16k.sft-ot3.arc-c\endcsname{52.6}
\expandafter\def\csname plang@phase2.smollm2-16k.sft-ot3.arc-e\endcsname{80.8}
\expandafter\def\csname plang@phase2.smollm2-16k.sft-ot3.boolq\endcsname{70.4}
\expandafter\def\csname plang@phase2.smollm2-16k.sft-ot3.csqa\endcsname{58.6}
\expandafter\def\csname plang@phase2.smollm2-16k.sft-ot3.copa\endcsname{88.0}
\expandafter\def\csname plang@phase2.smollm2-16k.sft-ot3.hellas\endcsname{70.9}
\expandafter\def\csname plang@phase2.smollm2-16k.sft-ot3.lambada\endcsname{64.1}
\expandafter\def\csname plang@phase2.smollm2-16k.sft-ot3.mmlu\endcsname{44.4}
\expandafter\def\csname plang@phase2.smollm2-16k.sft-ot3.obqa\endcsname{43.0}
\expandafter\def\csname plang@phase2.smollm2-16k.sft-ot3.piqa\endcsname{77.5}
\expandafter\def\csname plang@phase2.smollm2-16k.sft-ot3.winog\endcsname{66.1}
\expandafter\def\csname plang@phase2.smollm2-16k.sft-ot3.avg\endcsname{65.1}
\expandafter\def\csname plang@phase2.smollm2-instruct-16k.ot3.arc-c\endcsname{51.4}
\expandafter\def\csname plang@phase2.smollm2-instruct-16k.ot3.arc-e\endcsname{79.4}
\expandafter\def\csname plang@phase2.smollm2-instruct-16k.ot3.boolq\endcsname{75.9}
\expandafter\def\csname plang@phase2.smollm2-instruct-16k.ot3.csqa\endcsname{62.2}
\expandafter\def\csname plang@phase2.smollm2-instruct-16k.ot3.copa\endcsname{83.0}
\expandafter\def\csname plang@phase2.smollm2-instruct-16k.ot3.hellas\endcsname{71.1}
\expandafter\def\csname plang@phase2.smollm2-instruct-16k.ot3.lambada\endcsname{58.6}
\expandafter\def\csname plang@phase2.smollm2-instruct-16k.ot3.mmlu\endcsname{47.4}
\expandafter\def\csname plang@phase2.smollm2-instruct-16k.ot3.obqa\endcsname{44.4}
\expandafter\def\csname plang@phase2.smollm2-instruct-16k.ot3.piqa\endcsname{77.9}
\expandafter\def\csname plang@phase2.smollm2-instruct-16k.ot3.winog\endcsname{65.7}
\expandafter\def\csname plang@phase2.smollm2-instruct-16k.ot3.avg\endcsname{65.2}
\expandafter\def\csname plang@phase2.mv16k.arc-c.min\endcsname{39.3}
\expandafter\def\csname plang@phase2.mv16k.arc-c.max\endcsname{42.5}
\expandafter\def\csname plang@phase2.mv16k.arc-c.range\endcsname{39.3 to 42.5}
\expandafter\def\csname plang@phase2.mv16k.arc-e.min\endcsname{70.0}
\expandafter\def\csname plang@phase2.mv16k.arc-e.max\endcsname{70.9}
\expandafter\def\csname plang@phase2.mv16k.arc-e.range\endcsname{70.0 to 70.9}
\expandafter\def\csname plang@phase2.mv16k.boolq.min\endcsname{73.3}
\expandafter\def\csname plang@phase2.mv16k.boolq.max\endcsname{74.5}
\expandafter\def\csname plang@phase2.mv16k.boolq.range\endcsname{73.3 to 74.5}
\expandafter\def\csname plang@phase2.mv16k.csqa.min\endcsname{49.1}
\expandafter\def\csname plang@phase2.mv16k.csqa.max\endcsname{50.4}
\expandafter\def\csname plang@phase2.mv16k.csqa.range\endcsname{49.1 to 50.4}
\expandafter\def\csname plang@phase2.mv16k.copa.min\endcsname{69.0}
\expandafter\def\csname plang@phase2.mv16k.copa.max\endcsname{71.0}
\expandafter\def\csname plang@phase2.mv16k.copa.range\endcsname{69.0 to 71.0}
\expandafter\def\csname plang@phase2.mv16k.hellas.min\endcsname{54.1}
\expandafter\def\csname plang@phase2.mv16k.hellas.max\endcsname{55.5}
\expandafter\def\csname plang@phase2.mv16k.hellas.range\endcsname{54.1 to 55.5}
\expandafter\def\csname plang@phase2.mv16k.lambada.min\endcsname{48.7}
\expandafter\def\csname plang@phase2.mv16k.lambada.max\endcsname{49.0}
\expandafter\def\csname plang@phase2.mv16k.lambada.range\endcsname{48.7 to 49.0}
\expandafter\def\csname plang@phase2.mv16k.mmlu.min\endcsname{41.3}
\expandafter\def\csname plang@phase2.mv16k.mmlu.max\endcsname{41.3}
\expandafter\def\csname plang@phase2.mv16k.mmlu.range\endcsname{41.3}
\expandafter\def\csname plang@phase2.mv16k.obqa.min\endcsname{33.2}
\expandafter\def\csname plang@phase2.mv16k.obqa.max\endcsname{34.4}
\expandafter\def\csname plang@phase2.mv16k.obqa.range\endcsname{33.2 to 34.4}
\expandafter\def\csname plang@phase2.mv16k.piqa.min\endcsname{70.1}
\expandafter\def\csname plang@phase2.mv16k.piqa.max\endcsname{70.4}
\expandafter\def\csname plang@phase2.mv16k.piqa.range\endcsname{70.1 to 70.4}
\expandafter\def\csname plang@phase2.mv16k.winog.min\endcsname{58.6}
\expandafter\def\csname plang@phase2.mv16k.winog.max\endcsname{58.9}
\expandafter\def\csname plang@phase2.mv16k.winog.range\endcsname{58.6 to 58.9}
\expandafter\def\csname plang@phase2.mv16k.avg.min\endcsname{55.6}
\expandafter\def\csname plang@phase2.mv16k.avg.max\endcsname{55.7}
\expandafter\def\csname plang@phase2.mv16k.avg.range\endcsname{55.6 to 55.7}
\expandafter\def\csname plang@phase2.comma16k.arc-c.min\endcsname{36.0}
\expandafter\def\csname plang@phase2.comma16k.arc-c.max\endcsname{38.0}
\expandafter\def\csname plang@phase2.comma16k.arc-c.range\endcsname{36.0 to 38.0}
\expandafter\def\csname plang@phase2.comma16k.arc-e.min\endcsname{65.8}
\expandafter\def\csname plang@phase2.comma16k.arc-e.max\endcsname{66.5}
\expandafter\def\csname plang@phase2.comma16k.arc-e.range\endcsname{65.8 to 66.5}
\expandafter\def\csname plang@phase2.comma16k.boolq.min\endcsname{65.1}
\expandafter\def\csname plang@phase2.comma16k.boolq.max\endcsname{66.1}
\expandafter\def\csname plang@phase2.comma16k.boolq.range\endcsname{65.1 to 66.1}
\expandafter\def\csname plang@phase2.comma16k.csqa.min\endcsname{21.6}
\expandafter\def\csname plang@phase2.comma16k.csqa.max\endcsname{22.0}
\expandafter\def\csname plang@phase2.comma16k.csqa.range\endcsname{21.6 to 22.0}
\expandafter\def\csname plang@phase2.comma16k.copa.min\endcsname{71.0}
\expandafter\def\csname plang@phase2.comma16k.copa.max\endcsname{73.0}
\expandafter\def\csname plang@phase2.comma16k.copa.range\endcsname{71.0 to 73.0}
\expandafter\def\csname plang@phase2.comma16k.hellas.min\endcsname{51.1}
\expandafter\def\csname plang@phase2.comma16k.hellas.max\endcsname{53.8}
\expandafter\def\csname plang@phase2.comma16k.hellas.range\endcsname{51.1 to 53.8}
\expandafter\def\csname plang@phase2.comma16k.lambada.min\endcsname{49.3}
\expandafter\def\csname plang@phase2.comma16k.lambada.max\endcsname{53.7}
\expandafter\def\csname plang@phase2.comma16k.lambada.range\endcsname{49.3 to 53.7}
\expandafter\def\csname plang@phase2.comma16k.mmlu.min\endcsname{27.5}
\expandafter\def\csname plang@phase2.comma16k.mmlu.max\endcsname{27.6}
\expandafter\def\csname plang@phase2.comma16k.mmlu.range\endcsname{27.5 to 27.6}
\expandafter\def\csname plang@phase2.comma16k.obqa.min\endcsname{33.4}
\expandafter\def\csname plang@phase2.comma16k.obqa.max\endcsname{33.8}
\expandafter\def\csname plang@phase2.comma16k.obqa.range\endcsname{33.4 to 33.8}
\expandafter\def\csname plang@phase2.comma16k.piqa.min\endcsname{70.1}
\expandafter\def\csname plang@phase2.comma16k.piqa.max\endcsname{71.4}
\expandafter\def\csname plang@phase2.comma16k.piqa.range\endcsname{70.1 to 71.4}
\expandafter\def\csname plang@phase2.comma16k.winog.min\endcsname{58.9}
\expandafter\def\csname plang@phase2.comma16k.winog.max\endcsname{60.9}
\expandafter\def\csname plang@phase2.comma16k.winog.range\endcsname{58.9 to 60.9}
\expandafter\def\csname plang@phase2.comma16k.avg.min\endcsname{50.2}
\expandafter\def\csname plang@phase2.comma16k.avg.max\endcsname{51.3}
\expandafter\def\csname plang@phase2.comma16k.avg.range\endcsname{50.2 to 51.3}
\expandafter\def\csname plang@phase2.fineweb16k.arc-c.min\endcsname{47.4}
\expandafter\def\csname plang@phase2.fineweb16k.arc-c.max\endcsname{47.4}
\expandafter\def\csname plang@phase2.fineweb16k.arc-c.range\endcsname{47.4}
\expandafter\def\csname plang@phase2.fineweb16k.arc-e.min\endcsname{78.5}
\expandafter\def\csname plang@phase2.fineweb16k.arc-e.max\endcsname{78.5}
\expandafter\def\csname plang@phase2.fineweb16k.arc-e.range\endcsname{78.5}
\expandafter\def\csname plang@phase2.fineweb16k.boolq.min\endcsname{69.5}
\expandafter\def\csname plang@phase2.fineweb16k.boolq.max\endcsname{69.5}
\expandafter\def\csname plang@phase2.fineweb16k.boolq.range\endcsname{69.5}
\expandafter\def\csname plang@phase2.fineweb16k.csqa.min\endcsname{21.4}
\expandafter\def\csname plang@phase2.fineweb16k.csqa.max\endcsname{21.4}
\expandafter\def\csname plang@phase2.fineweb16k.csqa.range\endcsname{21.4}
\expandafter\def\csname plang@phase2.fineweb16k.copa.min\endcsname{83.0}
\expandafter\def\csname plang@phase2.fineweb16k.copa.max\endcsname{83.0}
\expandafter\def\csname plang@phase2.fineweb16k.copa.range\endcsname{83.0}
\expandafter\def\csname plang@phase2.fineweb16k.hellas.min\endcsname{66.7}
\expandafter\def\csname plang@phase2.fineweb16k.hellas.max\endcsname{66.7}
\expandafter\def\csname plang@phase2.fineweb16k.hellas.range\endcsname{66.7}
\expandafter\def\csname plang@phase2.fineweb16k.lambada.min\endcsname{54.0}
\expandafter\def\csname plang@phase2.fineweb16k.lambada.max\endcsname{54.0}
\expandafter\def\csname plang@phase2.fineweb16k.lambada.range\endcsname{54.0}
\expandafter\def\csname plang@phase2.fineweb16k.mmlu.min\endcsname{26.8}
\expandafter\def\csname plang@phase2.fineweb16k.mmlu.max\endcsname{26.8}
\expandafter\def\csname plang@phase2.fineweb16k.mmlu.range\endcsname{26.8}
\expandafter\def\csname plang@phase2.fineweb16k.obqa.min\endcsname{40.8}
\expandafter\def\csname plang@phase2.fineweb16k.obqa.max\endcsname{40.8}
\expandafter\def\csname plang@phase2.fineweb16k.obqa.range\endcsname{40.8}
\expandafter\def\csname plang@phase2.fineweb16k.piqa.min\endcsname{77.1}
\expandafter\def\csname plang@phase2.fineweb16k.piqa.max\endcsname{77.1}
\expandafter\def\csname plang@phase2.fineweb16k.piqa.range\endcsname{77.1}
\expandafter\def\csname plang@phase2.fineweb16k.winog.min\endcsname{63.2}
\expandafter\def\csname plang@phase2.fineweb16k.winog.max\endcsname{63.2}
\expandafter\def\csname plang@phase2.fineweb16k.winog.range\endcsname{63.2}
\expandafter\def\csname plang@phase2.fineweb16k.avg.min\endcsname{57.1}
\expandafter\def\csname plang@phase2.fineweb16k.avg.max\endcsname{57.1}
\expandafter\def\csname plang@phase2.fineweb16k.avg.range\endcsname{57.1}
\expandafter\def\csname plang@phase2.nemotron16k.arc-c.min\endcsname{51.6}
\expandafter\def\csname plang@phase2.nemotron16k.arc-c.max\endcsname{51.8}
\expandafter\def\csname plang@phase2.nemotron16k.arc-c.range\endcsname{51.6 to 51.8}
\expandafter\def\csname plang@phase2.nemotron16k.arc-e.min\endcsname{80.7}
\expandafter\def\csname plang@phase2.nemotron16k.arc-e.max\endcsname{80.7}
\expandafter\def\csname plang@phase2.nemotron16k.arc-e.range\endcsname{80.7}
\expandafter\def\csname plang@phase2.nemotron16k.boolq.min\endcsname{77.8}
\expandafter\def\csname plang@phase2.nemotron16k.boolq.max\endcsname{77.9}
\expandafter\def\csname plang@phase2.nemotron16k.boolq.range\endcsname{77.8 to 77.9}
\expandafter\def\csname plang@phase2.nemotron16k.csqa.min\endcsname{51.9}
\expandafter\def\csname plang@phase2.nemotron16k.csqa.max\endcsname{52.2}
\expandafter\def\csname plang@phase2.nemotron16k.csqa.range\endcsname{51.9 to 52.2}
\expandafter\def\csname plang@phase2.nemotron16k.copa.min\endcsname{84.0}
\expandafter\def\csname plang@phase2.nemotron16k.copa.max\endcsname{84.0}
\expandafter\def\csname plang@phase2.nemotron16k.copa.range\endcsname{84.0}
\expandafter\def\csname plang@phase2.nemotron16k.hellas.min\endcsname{72.0}
\expandafter\def\csname plang@phase2.nemotron16k.hellas.max\endcsname{72.0}
\expandafter\def\csname plang@phase2.nemotron16k.hellas.range\endcsname{72.0}
\expandafter\def\csname plang@phase2.nemotron16k.lambada.min\endcsname{57.2}
\expandafter\def\csname plang@phase2.nemotron16k.lambada.max\endcsname{57.2}
\expandafter\def\csname plang@phase2.nemotron16k.lambada.range\endcsname{57.2}
\expandafter\def\csname plang@phase2.nemotron16k.mmlu.min\endcsname{45.5}
\expandafter\def\csname plang@phase2.nemotron16k.mmlu.max\endcsname{45.5}
\expandafter\def\csname plang@phase2.nemotron16k.mmlu.range\endcsname{45.5}
\expandafter\def\csname plang@phase2.nemotron16k.obqa.min\endcsname{43.0}
\expandafter\def\csname plang@phase2.nemotron16k.obqa.max\endcsname{43.0}
\expandafter\def\csname plang@phase2.nemotron16k.obqa.range\endcsname{43.0}
\expandafter\def\csname plang@phase2.nemotron16k.piqa.min\endcsname{78.6}
\expandafter\def\csname plang@phase2.nemotron16k.piqa.max\endcsname{78.8}
\expandafter\def\csname plang@phase2.nemotron16k.piqa.range\endcsname{78.6 to 78.8}
\expandafter\def\csname plang@phase2.nemotron16k.winog.min\endcsname{65.4}
\expandafter\def\csname plang@phase2.nemotron16k.winog.max\endcsname{65.4}
\expandafter\def\csname plang@phase2.nemotron16k.winog.range\endcsname{65.4}
\expandafter\def\csname plang@phase2.nemotron16k.avg.min\endcsname{64.4}
\expandafter\def\csname plang@phase2.nemotron16k.avg.max\endcsname{64.4}
\expandafter\def\csname plang@phase2.nemotron16k.avg.range\endcsname{64.4}
\expandafter\def\csname plang@phase2.qwen25.arc-c.min\endcsname{50.8}
\expandafter\def\csname plang@phase2.qwen25.arc-c.max\endcsname{50.9}
\expandafter\def\csname plang@phase2.qwen25.arc-c.range\endcsname{50.8 to 50.9}
\expandafter\def\csname plang@phase2.qwen25.arc-e.min\endcsname{78.0}
\expandafter\def\csname plang@phase2.qwen25.arc-e.max\endcsname{78.1}
\expandafter\def\csname plang@phase2.qwen25.arc-e.range\endcsname{78.0 to 78.1}
\expandafter\def\csname plang@phase2.qwen25.boolq.min\endcsname{76.7}
\expandafter\def\csname plang@phase2.qwen25.boolq.max\endcsname{76.9}
\expandafter\def\csname plang@phase2.qwen25.boolq.range\endcsname{76.7 to 76.9}
\expandafter\def\csname plang@phase2.qwen25.csqa.min\endcsname{72.6}
\expandafter\def\csname plang@phase2.qwen25.csqa.max\endcsname{72.8}
\expandafter\def\csname plang@phase2.qwen25.csqa.range\endcsname{72.6 to 72.8}
\expandafter\def\csname plang@phase2.qwen25.copa.min\endcsname{84.0}
\expandafter\def\csname plang@phase2.qwen25.copa.max\endcsname{84.0}
\expandafter\def\csname plang@phase2.qwen25.copa.range\endcsname{84.0}
\expandafter\def\csname plang@phase2.qwen25.hellas.min\endcsname{67.3}
\expandafter\def\csname plang@phase2.qwen25.hellas.max\endcsname{67.5}
\expandafter\def\csname plang@phase2.qwen25.hellas.range\endcsname{67.3 to 67.5}
\expandafter\def\csname plang@phase2.qwen25.lambada.min\endcsname{46.2}
\expandafter\def\csname plang@phase2.qwen25.lambada.max\endcsname{46.3}
\expandafter\def\csname plang@phase2.qwen25.lambada.range\endcsname{46.2 to 46.3}
\expandafter\def\csname plang@phase2.qwen25.mmlu.min\endcsname{58.8}
\expandafter\def\csname plang@phase2.qwen25.mmlu.max\endcsname{58.8}
\expandafter\def\csname plang@phase2.qwen25.mmlu.range\endcsname{58.8}
\expandafter\def\csname plang@phase2.qwen25.obqa.min\endcsname{40.6}
\expandafter\def\csname plang@phase2.qwen25.obqa.max\endcsname{41.2}
\expandafter\def\csname plang@phase2.qwen25.obqa.range\endcsname{40.6 to 41.2}
\expandafter\def\csname plang@phase2.qwen25.piqa.min\endcsname{76.9}
\expandafter\def\csname plang@phase2.qwen25.piqa.max\endcsname{77.0}
\expandafter\def\csname plang@phase2.qwen25.piqa.range\endcsname{76.9 to 77.0}
\expandafter\def\csname plang@phase2.qwen25.winog.min\endcsname{63.1}
\expandafter\def\csname plang@phase2.qwen25.winog.max\endcsname{63.3}
\expandafter\def\csname plang@phase2.qwen25.winog.range\endcsname{63.1 to 63.3}
\expandafter\def\csname plang@phase2.qwen25.avg.min\endcsname{65.1}
\expandafter\def\csname plang@phase2.qwen25.avg.max\endcsname{65.1}
\expandafter\def\csname plang@phase2.qwen25.avg.range\endcsname{65.1}
\expandafter\def\csname plang@phase2.qwen3.arc-c.min\endcsname{49.0}
\expandafter\def\csname plang@phase2.qwen3.arc-c.max\endcsname{49.1}
\expandafter\def\csname plang@phase2.qwen3.arc-c.range\endcsname{49.0 to 49.1}
\expandafter\def\csname plang@phase2.qwen3.arc-e.min\endcsname{75.8}
\expandafter\def\csname plang@phase2.qwen3.arc-e.max\endcsname{76.1}
\expandafter\def\csname plang@phase2.qwen3.arc-e.range\endcsname{75.8 to 76.1}
\expandafter\def\csname plang@phase2.qwen3.boolq.min\endcsname{74.5}
\expandafter\def\csname plang@phase2.qwen3.boolq.max\endcsname{74.8}
\expandafter\def\csname plang@phase2.qwen3.boolq.range\endcsname{74.5 to 74.8}
\expandafter\def\csname plang@phase2.qwen3.csqa.min\endcsname{64.5}
\expandafter\def\csname plang@phase2.qwen3.csqa.max\endcsname{65.0}
\expandafter\def\csname plang@phase2.qwen3.csqa.range\endcsname{64.5 to 65.0}
\expandafter\def\csname plang@phase2.qwen3.copa.min\endcsname{81.0}
\expandafter\def\csname plang@phase2.qwen3.copa.max\endcsname{81.0}
\expandafter\def\csname plang@phase2.qwen3.copa.range\endcsname{81.0}
\expandafter\def\csname plang@phase2.qwen3.hellas.min\endcsname{59.3}
\expandafter\def\csname plang@phase2.qwen3.hellas.max\endcsname{59.5}
\expandafter\def\csname plang@phase2.qwen3.hellas.range\endcsname{59.3 to 59.5}
\expandafter\def\csname plang@phase2.qwen3.lambada.min\endcsname{42.8}
\expandafter\def\csname plang@phase2.qwen3.lambada.max\endcsname{43.0}
\expandafter\def\csname plang@phase2.qwen3.lambada.range\endcsname{42.8 to 43.0}
\expandafter\def\csname plang@phase2.qwen3.mmlu.min\endcsname{53.0}
\expandafter\def\csname plang@phase2.qwen3.mmlu.max\endcsname{53.1}
\expandafter\def\csname plang@phase2.qwen3.mmlu.range\endcsname{53.0 to 53.1}
\expandafter\def\csname plang@phase2.qwen3.obqa.min\endcsname{38.6}
\expandafter\def\csname plang@phase2.qwen3.obqa.max\endcsname{38.6}
\expandafter\def\csname plang@phase2.qwen3.obqa.range\endcsname{38.6}
\expandafter\def\csname plang@phase2.qwen3.piqa.min\endcsname{73.6}
\expandafter\def\csname plang@phase2.qwen3.piqa.max\endcsname{74.0}
\expandafter\def\csname plang@phase2.qwen3.piqa.range\endcsname{73.6 to 74.0}
\expandafter\def\csname plang@phase2.qwen3.winog.min\endcsname{60.5}
\expandafter\def\csname plang@phase2.qwen3.winog.max\endcsname{60.5}
\expandafter\def\csname plang@phase2.qwen3.winog.range\endcsname{60.5}
\expandafter\def\csname plang@phase2.qwen3.avg.min\endcsname{61.2}
\expandafter\def\csname plang@phase2.qwen3.avg.max\endcsname{61.3}
\expandafter\def\csname plang@phase2.qwen3.avg.range\endcsname{61.2 to 61.3}
\expandafter\def\csname plang@phase2.smollm2-16k.arc-c.min\endcsname{52.6}
\expandafter\def\csname plang@phase2.smollm2-16k.arc-c.max\endcsname{52.6}
\expandafter\def\csname plang@phase2.smollm2-16k.arc-c.range\endcsname{52.6}
\expandafter\def\csname plang@phase2.smollm2-16k.arc-e.min\endcsname{80.8}
\expandafter\def\csname plang@phase2.smollm2-16k.arc-e.max\endcsname{80.8}
\expandafter\def\csname plang@phase2.smollm2-16k.arc-e.range\endcsname{80.8}
\expandafter\def\csname plang@phase2.smollm2-16k.boolq.min\endcsname{70.4}
\expandafter\def\csname plang@phase2.smollm2-16k.boolq.max\endcsname{70.4}
\expandafter\def\csname plang@phase2.smollm2-16k.boolq.range\endcsname{70.4}
\expandafter\def\csname plang@phase2.smollm2-16k.csqa.min\endcsname{58.6}
\expandafter\def\csname plang@phase2.smollm2-16k.csqa.max\endcsname{58.6}
\expandafter\def\csname plang@phase2.smollm2-16k.csqa.range\endcsname{58.6}
\expandafter\def\csname plang@phase2.smollm2-16k.copa.min\endcsname{88.0}
\expandafter\def\csname plang@phase2.smollm2-16k.copa.max\endcsname{88.0}
\expandafter\def\csname plang@phase2.smollm2-16k.copa.range\endcsname{88.0}
\expandafter\def\csname plang@phase2.smollm2-16k.hellas.min\endcsname{70.9}
\expandafter\def\csname plang@phase2.smollm2-16k.hellas.max\endcsname{70.9}
\expandafter\def\csname plang@phase2.smollm2-16k.hellas.range\endcsname{70.9}
\expandafter\def\csname plang@phase2.smollm2-16k.lambada.min\endcsname{64.1}
\expandafter\def\csname plang@phase2.smollm2-16k.lambada.max\endcsname{64.1}
\expandafter\def\csname plang@phase2.smollm2-16k.lambada.range\endcsname{64.1}
\expandafter\def\csname plang@phase2.smollm2-16k.mmlu.min\endcsname{44.4}
\expandafter\def\csname plang@phase2.smollm2-16k.mmlu.max\endcsname{44.4}
\expandafter\def\csname plang@phase2.smollm2-16k.mmlu.range\endcsname{44.4}
\expandafter\def\csname plang@phase2.smollm2-16k.obqa.min\endcsname{43.0}
\expandafter\def\csname plang@phase2.smollm2-16k.obqa.max\endcsname{43.0}
\expandafter\def\csname plang@phase2.smollm2-16k.obqa.range\endcsname{43.0}
\expandafter\def\csname plang@phase2.smollm2-16k.piqa.min\endcsname{77.5}
\expandafter\def\csname plang@phase2.smollm2-16k.piqa.max\endcsname{77.5}
\expandafter\def\csname plang@phase2.smollm2-16k.piqa.range\endcsname{77.5}
\expandafter\def\csname plang@phase2.smollm2-16k.winog.min\endcsname{66.1}
\expandafter\def\csname plang@phase2.smollm2-16k.winog.max\endcsname{66.1}
\expandafter\def\csname plang@phase2.smollm2-16k.winog.range\endcsname{66.1}
\expandafter\def\csname plang@phase2.smollm2-16k.avg.min\endcsname{65.1}
\expandafter\def\csname plang@phase2.smollm2-16k.avg.max\endcsname{65.1}
\expandafter\def\csname plang@phase2.smollm2-16k.avg.range\endcsname{65.1}
\expandafter\def\csname plang@phase2.smollm2-instruct-16k.arc-c.min\endcsname{51.4}
\expandafter\def\csname plang@phase2.smollm2-instruct-16k.arc-c.max\endcsname{51.4}
\expandafter\def\csname plang@phase2.smollm2-instruct-16k.arc-c.range\endcsname{51.4}
\expandafter\def\csname plang@phase2.smollm2-instruct-16k.arc-e.min\endcsname{79.4}
\expandafter\def\csname plang@phase2.smollm2-instruct-16k.arc-e.max\endcsname{79.4}
\expandafter\def\csname plang@phase2.smollm2-instruct-16k.arc-e.range\endcsname{79.4}
\expandafter\def\csname plang@phase2.smollm2-instruct-16k.boolq.min\endcsname{75.9}
\expandafter\def\csname plang@phase2.smollm2-instruct-16k.boolq.max\endcsname{75.9}
\expandafter\def\csname plang@phase2.smollm2-instruct-16k.boolq.range\endcsname{75.9}
\expandafter\def\csname plang@phase2.smollm2-instruct-16k.csqa.min\endcsname{62.2}
\expandafter\def\csname plang@phase2.smollm2-instruct-16k.csqa.max\endcsname{62.2}
\expandafter\def\csname plang@phase2.smollm2-instruct-16k.csqa.range\endcsname{62.2}
\expandafter\def\csname plang@phase2.smollm2-instruct-16k.copa.min\endcsname{83.0}
\expandafter\def\csname plang@phase2.smollm2-instruct-16k.copa.max\endcsname{83.0}
\expandafter\def\csname plang@phase2.smollm2-instruct-16k.copa.range\endcsname{83.0}
\expandafter\def\csname plang@phase2.smollm2-instruct-16k.hellas.min\endcsname{71.1}
\expandafter\def\csname plang@phase2.smollm2-instruct-16k.hellas.max\endcsname{71.1}
\expandafter\def\csname plang@phase2.smollm2-instruct-16k.hellas.range\endcsname{71.1}
\expandafter\def\csname plang@phase2.smollm2-instruct-16k.lambada.min\endcsname{58.6}
\expandafter\def\csname plang@phase2.smollm2-instruct-16k.lambada.max\endcsname{58.6}
\expandafter\def\csname plang@phase2.smollm2-instruct-16k.lambada.range\endcsname{58.6}
\expandafter\def\csname plang@phase2.smollm2-instruct-16k.mmlu.min\endcsname{47.4}
\expandafter\def\csname plang@phase2.smollm2-instruct-16k.mmlu.max\endcsname{47.4}
\expandafter\def\csname plang@phase2.smollm2-instruct-16k.mmlu.range\endcsname{47.4}
\expandafter\def\csname plang@phase2.smollm2-instruct-16k.obqa.min\endcsname{44.4}
\expandafter\def\csname plang@phase2.smollm2-instruct-16k.obqa.max\endcsname{44.4}
\expandafter\def\csname plang@phase2.smollm2-instruct-16k.obqa.range\endcsname{44.4}
\expandafter\def\csname plang@phase2.smollm2-instruct-16k.piqa.min\endcsname{77.9}
\expandafter\def\csname plang@phase2.smollm2-instruct-16k.piqa.max\endcsname{77.9}
\expandafter\def\csname plang@phase2.smollm2-instruct-16k.piqa.range\endcsname{77.9}
\expandafter\def\csname plang@phase2.smollm2-instruct-16k.winog.min\endcsname{65.7}
\expandafter\def\csname plang@phase2.smollm2-instruct-16k.winog.max\endcsname{65.7}
\expandafter\def\csname plang@phase2.smollm2-instruct-16k.winog.range\endcsname{65.7}
\expandafter\def\csname plang@phase2.smollm2-instruct-16k.avg.min\endcsname{65.2}
\expandafter\def\csname plang@phase2.smollm2-instruct-16k.avg.max\endcsname{65.2}
\expandafter\def\csname plang@phase2.smollm2-instruct-16k.avg.range\endcsname{65.2}
\expandafter\def\csname plang@mask.masked.mv.sft.arc-c\endcsname{38.7}
\expandafter\def\csname plang@mask.masked.mv.sft.arc-e\endcsname{70.1}
\expandafter\def\csname plang@mask.masked.mv.sft.boolq\endcsname{74.6}
\expandafter\def\csname plang@mask.masked.mv.sft.csqa\endcsname{51.8}
\expandafter\def\csname plang@mask.masked.mv.sft.copa\endcsname{70.0}
\expandafter\def\csname plang@mask.masked.mv.sft.hellas\endcsname{54.9}
\expandafter\def\csname plang@mask.masked.mv.sft.lambada\endcsname{50.1}
\expandafter\def\csname plang@mask.masked.mv.sft.mmlu\endcsname{42.5}
\expandafter\def\csname plang@mask.masked.mv.sft.obqa\endcsname{34.6}
\expandafter\def\csname plang@mask.masked.mv.sft.piqa\endcsname{70.2}
\expandafter\def\csname plang@mask.masked.mv.sft.winog\endcsname{58.5}
\expandafter\def\csname plang@mask.masked.mv.sft.avg\endcsname{56.0}
\expandafter\def\csname plang@mask.masked.mv.dpo.arc-c\endcsname{38.5}
\expandafter\def\csname plang@mask.masked.mv.dpo.arc-e\endcsname{70.2}
\expandafter\def\csname plang@mask.masked.mv.dpo.boolq\endcsname{74.6}
\expandafter\def\csname plang@mask.masked.mv.dpo.csqa\endcsname{51.7}
\expandafter\def\csname plang@mask.masked.mv.dpo.copa\endcsname{71.0}
\expandafter\def\csname plang@mask.masked.mv.dpo.hellas\endcsname{55.0}
\expandafter\def\csname plang@mask.masked.mv.dpo.lambada\endcsname{50.3}
\expandafter\def\csname plang@mask.masked.mv.dpo.mmlu\endcsname{42.6}
\expandafter\def\csname plang@mask.masked.mv.dpo.obqa\endcsname{34.8}
\expandafter\def\csname plang@mask.masked.mv.dpo.piqa\endcsname{70.2}
\expandafter\def\csname plang@mask.masked.mv.dpo.winog\endcsname{57.8}
\expandafter\def\csname plang@mask.masked.mv.dpo.avg\endcsname{56.1}
\expandafter\def\csname plang@mask.masked.mv16k.sft.arc-c\endcsname{39.3}
\expandafter\def\csname plang@mask.masked.mv16k.sft.arc-e\endcsname{70.5}
\expandafter\def\csname plang@mask.masked.mv16k.sft.boolq\endcsname{74.9}
\expandafter\def\csname plang@mask.masked.mv16k.sft.csqa\endcsname{50.9}
\expandafter\def\csname plang@mask.masked.mv16k.sft.copa\endcsname{68.0}
\expandafter\def\csname plang@mask.masked.mv16k.sft.hellas\endcsname{53.6}
\expandafter\def\csname plang@mask.masked.mv16k.sft.lambada\endcsname{50.5}
\expandafter\def\csname plang@mask.masked.mv16k.sft.mmlu\endcsname{42.1}
\expandafter\def\csname plang@mask.masked.mv16k.sft.obqa\endcsname{34.4}
\expandafter\def\csname plang@mask.masked.mv16k.sft.piqa\endcsname{70.0}
\expandafter\def\csname plang@mask.masked.mv16k.sft.winog\endcsname{57.6}
\expandafter\def\csname plang@mask.masked.mv16k.sft.avg\endcsname{55.6}
\expandafter\def\csname plang@mask.masked.mv16k.dpo.arc-c\endcsname{39.4}
\expandafter\def\csname plang@mask.masked.mv16k.dpo.arc-e\endcsname{70.5}
\expandafter\def\csname plang@mask.masked.mv16k.dpo.boolq\endcsname{75.1}
\expandafter\def\csname plang@mask.masked.mv16k.dpo.csqa\endcsname{50.6}
\expandafter\def\csname plang@mask.masked.mv16k.dpo.copa\endcsname{69.0}
\expandafter\def\csname plang@mask.masked.mv16k.dpo.hellas\endcsname{53.7}
\expandafter\def\csname plang@mask.masked.mv16k.dpo.lambada\endcsname{50.7}
\expandafter\def\csname plang@mask.masked.mv16k.dpo.mmlu\endcsname{42.1}
\expandafter\def\csname plang@mask.masked.mv16k.dpo.obqa\endcsname{34.2}
\expandafter\def\csname plang@mask.masked.mv16k.dpo.piqa\endcsname{70.1}
\expandafter\def\csname plang@mask.masked.mv16k.dpo.winog\endcsname{57.6}
\expandafter\def\csname plang@mask.masked.mv16k.dpo.avg\endcsname{55.7}
\expandafter\def\csname plang@mask.unmasked.mv.sft.arc-c\endcsname{38.8}
\expandafter\def\csname plang@mask.unmasked.mv.sft.arc-e\endcsname{70.2}
\expandafter\def\csname plang@mask.unmasked.mv.sft.boolq\endcsname{73.2}
\expandafter\def\csname plang@mask.unmasked.mv.sft.csqa\endcsname{49.6}
\expandafter\def\csname plang@mask.unmasked.mv.sft.copa\endcsname{70.0}
\expandafter\def\csname plang@mask.unmasked.mv.sft.hellas\endcsname{55.7}
\expandafter\def\csname plang@mask.unmasked.mv.sft.lambada\endcsname{49.6}
\expandafter\def\csname plang@mask.unmasked.mv.sft.mmlu\endcsname{42.7}
\expandafter\def\csname plang@mask.unmasked.mv.sft.obqa\endcsname{34.4}
\expandafter\def\csname plang@mask.unmasked.mv.sft.piqa\endcsname{70.0}
\expandafter\def\csname plang@mask.unmasked.mv.sft.winog\endcsname{58.2}
\expandafter\def\csname plang@mask.unmasked.mv.sft.avg\endcsname{55.7}
\expandafter\def\csname plang@mask.unmasked.mv.dpo.arc-c\endcsname{38.8}
\expandafter\def\csname plang@mask.unmasked.mv.dpo.arc-e\endcsname{70.2}
\expandafter\def\csname plang@mask.unmasked.mv.dpo.boolq\endcsname{73.2}
\expandafter\def\csname plang@mask.unmasked.mv.dpo.csqa\endcsname{50.0}
\expandafter\def\csname plang@mask.unmasked.mv.dpo.copa\endcsname{71.0}
\expandafter\def\csname plang@mask.unmasked.mv.dpo.hellas\endcsname{55.8}
\expandafter\def\csname plang@mask.unmasked.mv.dpo.lambada\endcsname{49.8}
\expandafter\def\csname plang@mask.unmasked.mv.dpo.mmlu\endcsname{42.7}
\expandafter\def\csname plang@mask.unmasked.mv.dpo.obqa\endcsname{34.4}
\expandafter\def\csname plang@mask.unmasked.mv.dpo.piqa\endcsname{70.0}
\expandafter\def\csname plang@mask.unmasked.mv.dpo.winog\endcsname{58.2}
\expandafter\def\csname plang@mask.unmasked.mv.dpo.avg\endcsname{55.8}
\expandafter\def\csname plang@mask.unmasked.mv16k.sft.arc-c\endcsname{39.2}
\expandafter\def\csname plang@mask.unmasked.mv16k.sft.arc-e\endcsname{70.2}
\expandafter\def\csname plang@mask.unmasked.mv16k.sft.boolq\endcsname{72.9}
\expandafter\def\csname plang@mask.unmasked.mv16k.sft.csqa\endcsname{50.4}
\expandafter\def\csname plang@mask.unmasked.mv16k.sft.copa\endcsname{69.0}
\expandafter\def\csname plang@mask.unmasked.mv16k.sft.hellas\endcsname{54.9}
\expandafter\def\csname plang@mask.unmasked.mv16k.sft.lambada\endcsname{50.0}
\expandafter\def\csname plang@mask.unmasked.mv16k.sft.mmlu\endcsname{41.9}
\expandafter\def\csname plang@mask.unmasked.mv16k.sft.obqa\endcsname{34.2}
\expandafter\def\csname plang@mask.unmasked.mv16k.sft.piqa\endcsname{69.9}
\expandafter\def\csname plang@mask.unmasked.mv16k.sft.winog\endcsname{57.5}
\expandafter\def\csname plang@mask.unmasked.mv16k.sft.avg\endcsname{55.5}
\expandafter\def\csname plang@mask.unmasked.mv16k.dpo.arc-c\endcsname{39.2}
\expandafter\def\csname plang@mask.unmasked.mv16k.dpo.arc-e\endcsname{70.5}
\expandafter\def\csname plang@mask.unmasked.mv16k.dpo.boolq\endcsname{72.9}
\expandafter\def\csname plang@mask.unmasked.mv16k.dpo.csqa\endcsname{50.3}
\expandafter\def\csname plang@mask.unmasked.mv16k.dpo.copa\endcsname{69.0}
\expandafter\def\csname plang@mask.unmasked.mv16k.dpo.hellas\endcsname{55.0}
\expandafter\def\csname plang@mask.unmasked.mv16k.dpo.lambada\endcsname{50.2}
\expandafter\def\csname plang@mask.unmasked.mv16k.dpo.mmlu\endcsname{42.0}
\expandafter\def\csname plang@mask.unmasked.mv16k.dpo.obqa\endcsname{34.4}
\expandafter\def\csname plang@mask.unmasked.mv16k.dpo.piqa\endcsname{69.8}
\expandafter\def\csname plang@mask.unmasked.mv16k.dpo.winog\endcsname{57.4}
\expandafter\def\csname plang@mask.unmasked.mv16k.dpo.avg\endcsname{55.5}
\expandafter\def\csname plang@mask.masked.mv.arc-c.min\endcsname{38.5}
\expandafter\def\csname plang@mask.masked.mv.arc-c.max\endcsname{38.7}
\expandafter\def\csname plang@mask.masked.mv.arc-c.range\endcsname{38.5 to 38.7}
\expandafter\def\csname plang@mask.masked.mv.arc-e.min\endcsname{70.1}
\expandafter\def\csname plang@mask.masked.mv.arc-e.max\endcsname{70.2}
\expandafter\def\csname plang@mask.masked.mv.arc-e.range\endcsname{70.1 to 70.2}
\expandafter\def\csname plang@mask.masked.mv.boolq.min\endcsname{74.6}
\expandafter\def\csname plang@mask.masked.mv.boolq.max\endcsname{74.6}
\expandafter\def\csname plang@mask.masked.mv.boolq.range\endcsname{74.6}
\expandafter\def\csname plang@mask.masked.mv.csqa.min\endcsname{51.7}
\expandafter\def\csname plang@mask.masked.mv.csqa.max\endcsname{51.8}
\expandafter\def\csname plang@mask.masked.mv.csqa.range\endcsname{51.7 to 51.8}
\expandafter\def\csname plang@mask.masked.mv.copa.min\endcsname{70.0}
\expandafter\def\csname plang@mask.masked.mv.copa.max\endcsname{71.0}
\expandafter\def\csname plang@mask.masked.mv.copa.range\endcsname{70.0 to 71.0}
\expandafter\def\csname plang@mask.masked.mv.hellas.min\endcsname{54.9}
\expandafter\def\csname plang@mask.masked.mv.hellas.max\endcsname{55.0}
\expandafter\def\csname plang@mask.masked.mv.hellas.range\endcsname{54.9 to 55.0}
\expandafter\def\csname plang@mask.masked.mv.lambada.min\endcsname{50.1}
\expandafter\def\csname plang@mask.masked.mv.lambada.max\endcsname{50.3}
\expandafter\def\csname plang@mask.masked.mv.lambada.range\endcsname{50.1 to 50.3}
\expandafter\def\csname plang@mask.masked.mv.mmlu.min\endcsname{42.5}
\expandafter\def\csname plang@mask.masked.mv.mmlu.max\endcsname{42.6}
\expandafter\def\csname plang@mask.masked.mv.mmlu.range\endcsname{42.5 to 42.6}
\expandafter\def\csname plang@mask.masked.mv.obqa.min\endcsname{34.6}
\expandafter\def\csname plang@mask.masked.mv.obqa.max\endcsname{34.8}
\expandafter\def\csname plang@mask.masked.mv.obqa.range\endcsname{34.6 to 34.8}
\expandafter\def\csname plang@mask.masked.mv.piqa.min\endcsname{70.2}
\expandafter\def\csname plang@mask.masked.mv.piqa.max\endcsname{70.2}
\expandafter\def\csname plang@mask.masked.mv.piqa.range\endcsname{70.2}
\expandafter\def\csname plang@mask.masked.mv.winog.min\endcsname{57.8}
\expandafter\def\csname plang@mask.masked.mv.winog.max\endcsname{58.5}
\expandafter\def\csname plang@mask.masked.mv.winog.range\endcsname{57.8 to 58.5}
\expandafter\def\csname plang@mask.masked.mv.avg.min\endcsname{56.0}
\expandafter\def\csname plang@mask.masked.mv.avg.max\endcsname{56.1}
\expandafter\def\csname plang@mask.masked.mv.avg.range\endcsname{56.0 to 56.1}
\expandafter\def\csname plang@mask.masked.mv16k.arc-c.min\endcsname{39.3}
\expandafter\def\csname plang@mask.masked.mv16k.arc-c.max\endcsname{39.4}
\expandafter\def\csname plang@mask.masked.mv16k.arc-c.range\endcsname{39.3 to 39.4}
\expandafter\def\csname plang@mask.masked.mv16k.arc-e.min\endcsname{70.5}
\expandafter\def\csname plang@mask.masked.mv16k.arc-e.max\endcsname{70.5}
\expandafter\def\csname plang@mask.masked.mv16k.arc-e.range\endcsname{70.5}
\expandafter\def\csname plang@mask.masked.mv16k.boolq.min\endcsname{74.9}
\expandafter\def\csname plang@mask.masked.mv16k.boolq.max\endcsname{75.1}
\expandafter\def\csname plang@mask.masked.mv16k.boolq.range\endcsname{74.9 to 75.1}
\expandafter\def\csname plang@mask.masked.mv16k.csqa.min\endcsname{50.6}
\expandafter\def\csname plang@mask.masked.mv16k.csqa.max\endcsname{50.9}
\expandafter\def\csname plang@mask.masked.mv16k.csqa.range\endcsname{50.6 to 50.9}
\expandafter\def\csname plang@mask.masked.mv16k.copa.min\endcsname{68.0}
\expandafter\def\csname plang@mask.masked.mv16k.copa.max\endcsname{69.0}
\expandafter\def\csname plang@mask.masked.mv16k.copa.range\endcsname{68.0 to 69.0}
\expandafter\def\csname plang@mask.masked.mv16k.hellas.min\endcsname{53.6}
\expandafter\def\csname plang@mask.masked.mv16k.hellas.max\endcsname{53.7}
\expandafter\def\csname plang@mask.masked.mv16k.hellas.range\endcsname{53.6 to 53.7}
\expandafter\def\csname plang@mask.masked.mv16k.lambada.min\endcsname{50.5}
\expandafter\def\csname plang@mask.masked.mv16k.lambada.max\endcsname{50.7}
\expandafter\def\csname plang@mask.masked.mv16k.lambada.range\endcsname{50.5 to 50.7}
\expandafter\def\csname plang@mask.masked.mv16k.mmlu.min\endcsname{42.1}
\expandafter\def\csname plang@mask.masked.mv16k.mmlu.max\endcsname{42.1}
\expandafter\def\csname plang@mask.masked.mv16k.mmlu.range\endcsname{42.1}
\expandafter\def\csname plang@mask.masked.mv16k.obqa.min\endcsname{34.2}
\expandafter\def\csname plang@mask.masked.mv16k.obqa.max\endcsname{34.4}
\expandafter\def\csname plang@mask.masked.mv16k.obqa.range\endcsname{34.2 to 34.4}
\expandafter\def\csname plang@mask.masked.mv16k.piqa.min\endcsname{70.0}
\expandafter\def\csname plang@mask.masked.mv16k.piqa.max\endcsname{70.1}
\expandafter\def\csname plang@mask.masked.mv16k.piqa.range\endcsname{70.0 to 70.1}
\expandafter\def\csname plang@mask.masked.mv16k.winog.min\endcsname{57.6}
\expandafter\def\csname plang@mask.masked.mv16k.winog.max\endcsname{57.6}
\expandafter\def\csname plang@mask.masked.mv16k.winog.range\endcsname{57.6}
\expandafter\def\csname plang@mask.masked.mv16k.avg.min\endcsname{55.6}
\expandafter\def\csname plang@mask.masked.mv16k.avg.max\endcsname{55.7}
\expandafter\def\csname plang@mask.masked.mv16k.avg.range\endcsname{55.6 to 55.7}
\expandafter\def\csname plang@mask.unmasked.mv.arc-c.min\endcsname{38.8}
\expandafter\def\csname plang@mask.unmasked.mv.arc-c.max\endcsname{38.8}
\expandafter\def\csname plang@mask.unmasked.mv.arc-c.range\endcsname{38.8}
\expandafter\def\csname plang@mask.unmasked.mv.arc-e.min\endcsname{70.2}
\expandafter\def\csname plang@mask.unmasked.mv.arc-e.max\endcsname{70.2}
\expandafter\def\csname plang@mask.unmasked.mv.arc-e.range\endcsname{70.2}
\expandafter\def\csname plang@mask.unmasked.mv.boolq.min\endcsname{73.2}
\expandafter\def\csname plang@mask.unmasked.mv.boolq.max\endcsname{73.2}
\expandafter\def\csname plang@mask.unmasked.mv.boolq.range\endcsname{73.2}
\expandafter\def\csname plang@mask.unmasked.mv.csqa.min\endcsname{49.6}
\expandafter\def\csname plang@mask.unmasked.mv.csqa.max\endcsname{50.0}
\expandafter\def\csname plang@mask.unmasked.mv.csqa.range\endcsname{49.6 to 50.0}
\expandafter\def\csname plang@mask.unmasked.mv.copa.min\endcsname{70.0}
\expandafter\def\csname plang@mask.unmasked.mv.copa.max\endcsname{71.0}
\expandafter\def\csname plang@mask.unmasked.mv.copa.range\endcsname{70.0 to 71.0}
\expandafter\def\csname plang@mask.unmasked.mv.hellas.min\endcsname{55.7}
\expandafter\def\csname plang@mask.unmasked.mv.hellas.max\endcsname{55.8}
\expandafter\def\csname plang@mask.unmasked.mv.hellas.range\endcsname{55.7 to 55.8}
\expandafter\def\csname plang@mask.unmasked.mv.lambada.min\endcsname{49.6}
\expandafter\def\csname plang@mask.unmasked.mv.lambada.max\endcsname{49.8}
\expandafter\def\csname plang@mask.unmasked.mv.lambada.range\endcsname{49.6 to 49.8}
\expandafter\def\csname plang@mask.unmasked.mv.mmlu.min\endcsname{42.7}
\expandafter\def\csname plang@mask.unmasked.mv.mmlu.max\endcsname{42.7}
\expandafter\def\csname plang@mask.unmasked.mv.mmlu.range\endcsname{42.7}
\expandafter\def\csname plang@mask.unmasked.mv.obqa.min\endcsname{34.4}
\expandafter\def\csname plang@mask.unmasked.mv.obqa.max\endcsname{34.4}
\expandafter\def\csname plang@mask.unmasked.mv.obqa.range\endcsname{34.4}
\expandafter\def\csname plang@mask.unmasked.mv.piqa.min\endcsname{70.0}
\expandafter\def\csname plang@mask.unmasked.mv.piqa.max\endcsname{70.0}
\expandafter\def\csname plang@mask.unmasked.mv.piqa.range\endcsname{70.0}
\expandafter\def\csname plang@mask.unmasked.mv.winog.min\endcsname{58.2}
\expandafter\def\csname plang@mask.unmasked.mv.winog.max\endcsname{58.2}
\expandafter\def\csname plang@mask.unmasked.mv.winog.range\endcsname{58.2}
\expandafter\def\csname plang@mask.unmasked.mv.avg.min\endcsname{55.7}
\expandafter\def\csname plang@mask.unmasked.mv.avg.max\endcsname{55.8}
\expandafter\def\csname plang@mask.unmasked.mv.avg.range\endcsname{55.7 to 55.8}
\expandafter\def\csname plang@mask.unmasked.mv16k.arc-c.min\endcsname{39.2}
\expandafter\def\csname plang@mask.unmasked.mv16k.arc-c.max\endcsname{39.2}
\expandafter\def\csname plang@mask.unmasked.mv16k.arc-c.range\endcsname{39.2}
\expandafter\def\csname plang@mask.unmasked.mv16k.arc-e.min\endcsname{70.2}
\expandafter\def\csname plang@mask.unmasked.mv16k.arc-e.max\endcsname{70.5}
\expandafter\def\csname plang@mask.unmasked.mv16k.arc-e.range\endcsname{70.2 to 70.5}
\expandafter\def\csname plang@mask.unmasked.mv16k.boolq.min\endcsname{72.9}
\expandafter\def\csname plang@mask.unmasked.mv16k.boolq.max\endcsname{72.9}
\expandafter\def\csname plang@mask.unmasked.mv16k.boolq.range\endcsname{72.9}
\expandafter\def\csname plang@mask.unmasked.mv16k.csqa.min\endcsname{50.3}
\expandafter\def\csname plang@mask.unmasked.mv16k.csqa.max\endcsname{50.4}
\expandafter\def\csname plang@mask.unmasked.mv16k.csqa.range\endcsname{50.3 to 50.4}
\expandafter\def\csname plang@mask.unmasked.mv16k.copa.min\endcsname{69.0}
\expandafter\def\csname plang@mask.unmasked.mv16k.copa.max\endcsname{69.0}
\expandafter\def\csname plang@mask.unmasked.mv16k.copa.range\endcsname{69.0}
\expandafter\def\csname plang@mask.unmasked.mv16k.hellas.min\endcsname{54.9}
\expandafter\def\csname plang@mask.unmasked.mv16k.hellas.max\endcsname{55.0}
\expandafter\def\csname plang@mask.unmasked.mv16k.hellas.range\endcsname{54.9 to 55.0}
\expandafter\def\csname plang@mask.unmasked.mv16k.lambada.min\endcsname{50.0}
\expandafter\def\csname plang@mask.unmasked.mv16k.lambada.max\endcsname{50.2}
\expandafter\def\csname plang@mask.unmasked.mv16k.lambada.range\endcsname{50.0 to 50.2}
\expandafter\def\csname plang@mask.unmasked.mv16k.mmlu.min\endcsname{41.9}
\expandafter\def\csname plang@mask.unmasked.mv16k.mmlu.max\endcsname{42.0}
\expandafter\def\csname plang@mask.unmasked.mv16k.mmlu.range\endcsname{41.9 to 42.0}
\expandafter\def\csname plang@mask.unmasked.mv16k.obqa.min\endcsname{34.2}
\expandafter\def\csname plang@mask.unmasked.mv16k.obqa.max\endcsname{34.4}
\expandafter\def\csname plang@mask.unmasked.mv16k.obqa.range\endcsname{34.2 to 34.4}
\expandafter\def\csname plang@mask.unmasked.mv16k.piqa.min\endcsname{69.8}
\expandafter\def\csname plang@mask.unmasked.mv16k.piqa.max\endcsname{69.9}
\expandafter\def\csname plang@mask.unmasked.mv16k.piqa.range\endcsname{69.8 to 69.9}
\expandafter\def\csname plang@mask.unmasked.mv16k.winog.min\endcsname{57.4}
\expandafter\def\csname plang@mask.unmasked.mv16k.winog.max\endcsname{57.5}
\expandafter\def\csname plang@mask.unmasked.mv16k.winog.range\endcsname{57.4 to 57.5}
\expandafter\def\csname plang@mask.unmasked.mv16k.avg.min\endcsname{55.5}
\expandafter\def\csname plang@mask.unmasked.mv16k.avg.max\endcsname{55.5}
\expandafter\def\csname plang@mask.unmasked.mv16k.avg.range\endcsname{55.5}
\expandafter\def\csname plang@mask.gap.arc-c.min\endcsname{\ensuremath{-0.3}}
\expandafter\def\csname plang@mask.gap.arc-c.max\endcsname{0.3}
\expandafter\def\csname plang@mask.gap.arc-c.range\endcsname{\ensuremath{-0.3} to 0.3}
\expandafter\def\csname plang@mask.gap.arc-e.min\endcsname{\ensuremath{-0.3}}
\expandafter\def\csname plang@mask.gap.arc-e.max\endcsname{0.1}
\expandafter\def\csname plang@mask.gap.arc-e.range\endcsname{\ensuremath{-0.3} to 0.1}
\expandafter\def\csname plang@mask.gap.boolq.min\endcsname{\ensuremath{-2.3}}
\expandafter\def\csname plang@mask.gap.boolq.max\endcsname{\ensuremath{-1.3}}
\expandafter\def\csname plang@mask.gap.boolq.range\endcsname{\ensuremath{-2.3} to \ensuremath{-1.3}}
\expandafter\def\csname plang@mask.gap.csqa.min\endcsname{\ensuremath{-2.1}}
\expandafter\def\csname plang@mask.gap.csqa.max\endcsname{\ensuremath{-0.3}}
\expandafter\def\csname plang@mask.gap.csqa.range\endcsname{\ensuremath{-2.1} to \ensuremath{-0.3}}
\expandafter\def\csname plang@mask.gap.copa.min\endcsname{0.0}
\expandafter\def\csname plang@mask.gap.copa.max\endcsname{1.0}
\expandafter\def\csname plang@mask.gap.copa.range\endcsname{0.0 to 1.0}
\expandafter\def\csname plang@mask.gap.hellas.min\endcsname{0.8}
\expandafter\def\csname plang@mask.gap.hellas.max\endcsname{1.3}
\expandafter\def\csname plang@mask.gap.hellas.range\endcsname{0.8 to 1.3}
\expandafter\def\csname plang@mask.gap.lambada.min\endcsname{\ensuremath{-0.6}}
\expandafter\def\csname plang@mask.gap.lambada.max\endcsname{\ensuremath{-0.5}}
\expandafter\def\csname plang@mask.gap.lambada.range\endcsname{\ensuremath{-0.6} to \ensuremath{-0.5}}
\expandafter\def\csname plang@mask.gap.mmlu.min\endcsname{\ensuremath{-0.2}}
\expandafter\def\csname plang@mask.gap.mmlu.max\endcsname{0.2}
\expandafter\def\csname plang@mask.gap.mmlu.range\endcsname{\ensuremath{-0.2} to 0.2}
\expandafter\def\csname plang@mask.gap.obqa.min\endcsname{\ensuremath{-0.4}}
\expandafter\def\csname plang@mask.gap.obqa.max\endcsname{0.2}
\expandafter\def\csname plang@mask.gap.obqa.range\endcsname{\ensuremath{-0.4} to 0.2}
\expandafter\def\csname plang@mask.gap.piqa.min\endcsname{\ensuremath{-0.3}}
\expandafter\def\csname plang@mask.gap.piqa.max\endcsname{\ensuremath{-0.1}}
\expandafter\def\csname plang@mask.gap.piqa.range\endcsname{\ensuremath{-0.3} to \ensuremath{-0.1}}
\expandafter\def\csname plang@mask.gap.winog.min\endcsname{\ensuremath{-0.2}}
\expandafter\def\csname plang@mask.gap.winog.max\endcsname{0.4}
\expandafter\def\csname plang@mask.gap.winog.range\endcsname{\ensuremath{-0.2} to 0.4}
\expandafter\def\csname plang@mask.gap.avg.min\endcsname{\ensuremath{-0.3}}
\expandafter\def\csname plang@mask.gap.avg.max\endcsname{\ensuremath{-0.2}}
\expandafter\def\csname plang@mask.gap.avg.range\endcsname{\ensuremath{-0.3} to \ensuremath{-0.2}}
\expandafter\def\csname plang@phase2.qwen25.loss.arc-c.min\endcsname{3.0}
\expandafter\def\csname plang@phase2.qwen25.loss.arc-c.max\endcsname{3.1}
\expandafter\def\csname plang@phase2.qwen25.loss.arc-c.range\endcsname{3.0 to 3.1}
\expandafter\def\csname plang@phase2.qwen25.loss.arc-e.min\endcsname{2.4}
\expandafter\def\csname plang@phase2.qwen25.loss.arc-e.max\endcsname{2.5}
\expandafter\def\csname plang@phase2.qwen25.loss.arc-e.range\endcsname{2.4 to 2.5}
\expandafter\def\csname plang@phase2.qwen25.loss.boolq.min\endcsname{1.6}
\expandafter\def\csname plang@phase2.qwen25.loss.boolq.max\endcsname{1.7}
\expandafter\def\csname plang@phase2.qwen25.loss.boolq.range\endcsname{1.6 to 1.7}
\expandafter\def\csname plang@phase2.qwen25.loss.csqa.min\endcsname{3.0}
\expandafter\def\csname plang@phase2.qwen25.loss.csqa.max\endcsname{3.3}
\expandafter\def\csname plang@phase2.qwen25.loss.csqa.range\endcsname{3.0 to 3.3}
\expandafter\def\csname plang@phase2.qwen25.loss.copa.min\endcsname{\ensuremath{-1.0}}
\expandafter\def\csname plang@phase2.qwen25.loss.copa.max\endcsname{\ensuremath{-1.0}}
\expandafter\def\csname plang@phase2.qwen25.loss.copa.range\endcsname{\ensuremath{-1.0}}
\expandafter\def\csname plang@phase2.qwen25.loss.hellas.min\endcsname{0.5}
\expandafter\def\csname plang@phase2.qwen25.loss.hellas.max\endcsname{0.7}
\expandafter\def\csname plang@phase2.qwen25.loss.hellas.range\endcsname{0.5 to 0.7}
\expandafter\def\csname plang@phase2.qwen25.loss.lambada.min\endcsname{16.7}
\expandafter\def\csname plang@phase2.qwen25.loss.lambada.max\endcsname{16.7}
\expandafter\def\csname plang@phase2.qwen25.loss.lambada.range\endcsname{16.7}
\expandafter\def\csname plang@phase2.qwen25.loss.mmlu.min\endcsname{2.1}
\expandafter\def\csname plang@phase2.qwen25.loss.mmlu.max\endcsname{2.2}
\expandafter\def\csname plang@phase2.qwen25.loss.mmlu.range\endcsname{2.1 to 2.2}
\expandafter\def\csname plang@phase2.qwen25.loss.obqa.min\endcsname{\ensuremath{-0.4}}
\expandafter\def\csname plang@phase2.qwen25.loss.obqa.max\endcsname{0.2}
\expandafter\def\csname plang@phase2.qwen25.loss.obqa.range\endcsname{\ensuremath{-0.4} to 0.2}
\expandafter\def\csname plang@phase2.qwen25.loss.piqa.min\endcsname{0.2}
\expandafter\def\csname plang@phase2.qwen25.loss.piqa.max\endcsname{0.3}
\expandafter\def\csname plang@phase2.qwen25.loss.piqa.range\endcsname{0.2 to 0.3}
\expandafter\def\csname plang@phase2.qwen25.loss.winog.min\endcsname{0.1}
\expandafter\def\csname plang@phase2.qwen25.loss.winog.max\endcsname{0.3}
\expandafter\def\csname plang@phase2.qwen25.loss.winog.range\endcsname{0.1 to 0.3}
\expandafter\def\csname plang@phase2.qwen25.loss.avg.min\endcsname{2.6}
\expandafter\def\csname plang@phase2.qwen25.loss.avg.max\endcsname{2.7}
\expandafter\def\csname plang@phase2.qwen25.loss.avg.range\endcsname{2.6 to 2.7}
\expandafter\def\csname plang@phase2.qwen3.loss.arc-c.min\endcsname{4.9}
\expandafter\def\csname plang@phase2.qwen3.loss.arc-c.max\endcsname{5.0}
\expandafter\def\csname plang@phase2.qwen3.loss.arc-c.range\endcsname{4.9 to 5.0}
\expandafter\def\csname plang@phase2.qwen3.loss.arc-e.min\endcsname{6.1}
\expandafter\def\csname plang@phase2.qwen3.loss.arc-e.max\endcsname{6.4}
\expandafter\def\csname plang@phase2.qwen3.loss.arc-e.range\endcsname{6.1 to 6.4}
\expandafter\def\csname plang@phase2.qwen3.loss.boolq.min\endcsname{7.8}
\expandafter\def\csname plang@phase2.qwen3.loss.boolq.max\endcsname{8.1}
\expandafter\def\csname plang@phase2.qwen3.loss.boolq.range\endcsname{7.8 to 8.1}
\expandafter\def\csname plang@phase2.qwen3.loss.csqa.min\endcsname{10.7}
\expandafter\def\csname plang@phase2.qwen3.loss.csqa.max\endcsname{11.2}
\expandafter\def\csname plang@phase2.qwen3.loss.csqa.range\endcsname{10.7 to 11.2}
\expandafter\def\csname plang@phase2.qwen3.loss.copa.min\endcsname{1.0}
\expandafter\def\csname plang@phase2.qwen3.loss.copa.max\endcsname{1.0}
\expandafter\def\csname plang@phase2.qwen3.loss.copa.range\endcsname{1.0}
\expandafter\def\csname plang@phase2.qwen3.loss.hellas.min\endcsname{7.6}
\expandafter\def\csname plang@phase2.qwen3.loss.hellas.max\endcsname{7.8}
\expandafter\def\csname plang@phase2.qwen3.loss.hellas.range\endcsname{7.6 to 7.8}
\expandafter\def\csname plang@phase2.qwen3.loss.lambada.min\endcsname{20.9}
\expandafter\def\csname plang@phase2.qwen3.loss.lambada.max\endcsname{21.1}
\expandafter\def\csname plang@phase2.qwen3.loss.lambada.range\endcsname{20.9 to 21.1}
\expandafter\def\csname plang@phase2.qwen3.loss.mmlu.min\endcsname{9.6}
\expandafter\def\csname plang@phase2.qwen3.loss.mmlu.max\endcsname{9.7}
\expandafter\def\csname plang@phase2.qwen3.loss.mmlu.range\endcsname{9.6 to 9.7}
\expandafter\def\csname plang@phase2.qwen3.loss.obqa.min\endcsname{0.4}
\expandafter\def\csname plang@phase2.qwen3.loss.obqa.max\endcsname{0.4}
\expandafter\def\csname plang@phase2.qwen3.loss.obqa.range\endcsname{0.4}
\expandafter\def\csname plang@phase2.qwen3.loss.piqa.min\endcsname{2.5}
\expandafter\def\csname plang@phase2.qwen3.loss.piqa.max\endcsname{2.9}
\expandafter\def\csname plang@phase2.qwen3.loss.piqa.range\endcsname{2.5 to 2.9}
\expandafter\def\csname plang@phase2.qwen3.loss.winog.min\endcsname{3.9}
\expandafter\def\csname plang@phase2.qwen3.loss.winog.max\endcsname{3.9}
\expandafter\def\csname plang@phase2.qwen3.loss.winog.range\endcsname{3.9}
\expandafter\def\csname plang@phase2.qwen3.loss.avg.min\endcsname{6.9}
\expandafter\def\csname plang@phase2.qwen3.loss.avg.max\endcsname{7.0}
\expandafter\def\csname plang@phase2.qwen3.loss.avg.range\endcsname{6.9 to 7.0}

\providecommand{\psetup}[1]{\ifcsname psetup@#1\endcsname\csname psetup@#1\endcsname\else\textbf{??#1??}\fi}
\expandafter\def\csname psetup@arch.0.4b.emb\endcsname{0.05}
\expandafter\def\csname psetup@arch.0.4b.layers\endcsname{22}
\expandafter\def\csname psetup@arch.0.4b.nonemb\endcsname{0.35}
\expandafter\def\csname psetup@arch.0.4b.params\endcsname{0.40}
\expandafter\def\csname psetup@arch.1.7b.emb\endcsname{0.10}
\expandafter\def\csname psetup@arch.1.7b.layers\endcsname{24}
\expandafter\def\csname psetup@arch.1.7b.nonemb\endcsname{1.61}
\expandafter\def\csname psetup@arch.1.7b.params\endcsname{1.71}
\expandafter\def\csname psetup@budget.qwen25.ratio\endcsname{60.0}
\expandafter\def\csname psetup@budget.qwen25.ratio.whole\endcsname{60}
\expandafter\def\csname psetup@budget.qwen25.tokens\endcsname{18}
\expandafter\def\csname psetup@budget.qwen3.ratio\endcsname{120.0}
\expandafter\def\csname psetup@budget.qwen3.ratio.whole\endcsname{120}
\expandafter\def\csname psetup@budget.qwen3.tokens\endcsname{36}
\expandafter\def\csname psetup@budget.reference.tokens\endcsname{0.3}
\expandafter\def\csname psetup@budget.smollm2.ratio\endcsname{36.7}
\expandafter\def\csname psetup@budget.smollm2.ratio.whole\endcsname{37}
\expandafter\def\csname psetup@budget.smollm2.tokens\endcsname{11}
\expandafter\def\csname psetup@domain.code.n\endcsname{3}
\expandafter\def\csname psetup@domain.code.n.word\endcsname{three}
\expandafter\def\csname psetup@domain.code.weight\endcsname{27}
\expandafter\def\csname psetup@domain.instruction.n\endcsname{1}
\expandafter\def\csname psetup@domain.instruction.n.word\endcsname{one}
\expandafter\def\csname psetup@domain.instruction.weight\endcsname{9}
\expandafter\def\csname psetup@domain.math.n\endcsname{5}
\expandafter\def\csname psetup@domain.math.n.word\endcsname{five}
\expandafter\def\csname psetup@domain.math.weight\endcsname{45}
\expandafter\def\csname psetup@domain.science.n\endcsname{2}
\expandafter\def\csname psetup@domain.science.n.word\endcsname{two}
\expandafter\def\csname psetup@domain.science.weight\endcsname{18}
\expandafter\def\csname psetup@fl.arms.ot2.extra\endcsname{58{,}310}
\expandafter\def\csname psetup@fl.arms.ot2.extra.tokens\endcsname{0.46}
\expandafter\def\csname psetup@fl.noinstruct.pool\endcsname{237.5}
\expandafter\def\csname psetup@fl.noinstruct.repeat\endcsname{21}
\expandafter\def\csname psetup@fl.share.mv\endcsname{45.0}
\expandafter\def\csname psetup@fl.share.mv.tokens\endcsname{135}
\expandafter\def\csname psetup@fl.share.ref\endcsname{42.1}
\expandafter\def\csname psetup@fl.share.ref.passes\endcsname{0.72}
\expandafter\def\csname psetup@fl.share.ref.tokens\endcsname{126}
\expandafter\def\csname psetup@gpu.longctx.each\endcsname{12}
\expandafter\def\csname psetup@gpu.longctx.gpus\endcsname{8}
\expandafter\def\csname psetup@gpu.longctx.gpus-per-node\endcsname{4}
\expandafter\def\csname psetup@gpu.longctx.nodes\endcsname{2}
\expandafter\def\csname psetup@gpu.longctx.runs\endcsname{5}
\expandafter\def\csname psetup@gpu.longctx.total\endcsname{60}
\expandafter\def\csname psetup@gpu.ot30k.gpus\endcsname{32}
\expandafter\def\csname psetup@gpu.ot30k.runs\endcsname{18}
\expandafter\def\csname psetup@gpu.ot30k.smollm2-instruct\endcsname{48}
\expandafter\def\csname psetup@gpu.ot30k.total\endcsname{1,417}
\expandafter\def\csname psetup@lang.arc-c.shots\endcsname{10}
\expandafter\def\csname psetup@lang.arc-e.shots\endcsname{10}
\expandafter\def\csname psetup@lang.boolq.shots\endcsname{10}
\expandafter\def\csname psetup@lang.copa.shots\endcsname{0}
\expandafter\def\csname psetup@lang.csqa.shots\endcsname{10}
\expandafter\def\csname psetup@lang.hellas.shots\endcsname{10}
\expandafter\def\csname psetup@lang.lambada.shots\endcsname{0}
\expandafter\def\csname psetup@lang.mmlu.shots\endcsname{5}
\expandafter\def\csname psetup@lang.obqa.shots\endcsname{0}
\expandafter\def\csname psetup@lang.piqa.shots\endcsname{10}
\expandafter\def\csname psetup@lang.winog.shots\endcsname{0}
\expandafter\def\csname psetup@post.dpo.beta\endcsname{5}
\expandafter\def\csname psetup@post.dpo.max-length\endcsname{2,048}
\expandafter\def\csname psetup@post.reasoning.max-length\endcsname{16,384}
\expandafter\def\csname psetup@post.sft.max-length\endcsname{4,096}
\expandafter\def\csname psetup@proto-a.a24.max-tokens\endcsname{32,768}
\expandafter\def\csname psetup@proto-a.a24.metric\endcsname{Accuracy}
\expandafter\def\csname psetup@proto-a.a24.shots\endcsname{0}
\expandafter\def\csname psetup@proto-a.a24.task\endcsname{AIME24}
\expandafter\def\csname psetup@proto-a.a25.max-tokens\endcsname{32,768}
\expandafter\def\csname psetup@proto-a.a25.metric\endcsname{Accuracy}
\expandafter\def\csname psetup@proto-a.a25.shots\endcsname{0}
\expandafter\def\csname psetup@proto-a.a25.task\endcsname{AIME25}
\expandafter\def\csname psetup@proto-a.amc.max-tokens\endcsname{32,768}
\expandafter\def\csname psetup@proto-a.amc.metric\endcsname{Accuracy}
\expandafter\def\csname psetup@proto-a.amc.shots\endcsname{0}
\expandafter\def\csname psetup@proto-a.amc.task\endcsname{AMC23}
\expandafter\def\csname psetup@proto-a.gpqa.max-tokens\endcsname{32,768}
\expandafter\def\csname psetup@proto-a.gpqa.metric\endcsname{Accuracy}
\expandafter\def\csname psetup@proto-a.gpqa.shots\endcsname{0}
\expandafter\def\csname psetup@proto-a.gpqa.task\endcsname{GPQA-Diamond}
\expandafter\def\csname psetup@proto-a.gsm8k.max-tokens\endcsname{2,048}
\expandafter\def\csname psetup@proto-a.gsm8k.metric\endcsname{Exact match (flexible extract)}
\expandafter\def\csname psetup@proto-a.gsm8k.shots\endcsname{5}
\expandafter\def\csname psetup@proto-a.gsm8k.task\endcsname{GSM8K}
\expandafter\def\csname psetup@proto-a.he.max-tokens\endcsname{2,048}
\expandafter\def\csname psetup@proto-a.he.metric\endcsname{Pass@1 (\texttt{python\_pass@1})}
\expandafter\def\csname psetup@proto-a.he.shots\endcsname{0}
\expandafter\def\csname psetup@proto-a.he.task\endcsname{HumanEval}
\expandafter\def\csname psetup@proto-a.ife.max-tokens\endcsname{2,048}
\expandafter\def\csname psetup@proto-a.ife.metric\endcsname{Instruction-level accuracy (strict)}
\expandafter\def\csname psetup@proto-a.ife.shots\endcsname{0}
\expandafter\def\csname psetup@proto-a.ife.task\endcsname{IFEval}
\expandafter\def\csname psetup@proto-a.jee.max-tokens\endcsname{32,768}
\expandafter\def\csname psetup@proto-a.jee.metric\endcsname{Accuracy (JEE score)}
\expandafter\def\csname psetup@proto-a.jee.shots\endcsname{0}
\expandafter\def\csname psetup@proto-a.jee.task\endcsname{JEEBench}
\expandafter\def\csname psetup@proto-a.lcb.max-tokens\endcsname{32,768}
\expandafter\def\csname psetup@proto-a.lcb.metric\endcsname{Pass@1}
\expandafter\def\csname psetup@proto-a.lcb.shots\endcsname{0}
\expandafter\def\csname psetup@proto-a.lcb.task\endcsname{LiveCodeBench (v5)}
\expandafter\def\csname psetup@proto-a.m500.max-tokens\endcsname{32,768}
\expandafter\def\csname psetup@proto-a.m500.metric\endcsname{Accuracy}
\expandafter\def\csname psetup@proto-a.m500.shots\endcsname{0}
\expandafter\def\csname psetup@proto-a.m500.task\endcsname{MATH500}
\expandafter\def\csname psetup@proto-a.mbpp.max-tokens\endcsname{2,048}
\expandafter\def\csname psetup@proto-a.mbpp.metric\endcsname{Functional Pass@1}
\expandafter\def\csname psetup@proto-a.mbpp.shots\endcsname{3}
\expandafter\def\csname psetup@proto-a.mbpp.task\endcsname{MBPP}
\expandafter\def\csname psetup@proto-b.a24.max-tokens\endcsname{32,000}
\expandafter\def\csname psetup@proto-b.a24.metric\endcsname{Accuracy}
\expandafter\def\csname psetup@proto-b.a24.shots\endcsname{0}
\expandafter\def\csname psetup@proto-b.a24.task\endcsname{AIME24}
\expandafter\def\csname psetup@proto-b.a25.max-tokens\endcsname{32,000}
\expandafter\def\csname psetup@proto-b.a25.metric\endcsname{Accuracy}
\expandafter\def\csname psetup@proto-b.a25.shots\endcsname{0}
\expandafter\def\csname psetup@proto-b.a25.task\endcsname{AIME25}
\expandafter\def\csname psetup@proto-b.amc.max-tokens\endcsname{32,000}
\expandafter\def\csname psetup@proto-b.amc.metric\endcsname{Accuracy}
\expandafter\def\csname psetup@proto-b.amc.shots\endcsname{0}
\expandafter\def\csname psetup@proto-b.amc.task\endcsname{AMC23}
\expandafter\def\csname psetup@proto-b.gpqa.max-tokens\endcsname{32,000}
\expandafter\def\csname psetup@proto-b.gpqa.metric\endcsname{Accuracy}
\expandafter\def\csname psetup@proto-b.gpqa.shots\endcsname{0}
\expandafter\def\csname psetup@proto-b.gpqa.task\endcsname{GPQA-Diamond}
\expandafter\def\csname psetup@proto-b.gsm8k.max-tokens\endcsname{16,000}
\expandafter\def\csname psetup@proto-b.gsm8k.metric\endcsname{Exact match (flexible extract)}
\expandafter\def\csname psetup@proto-b.gsm8k.shots\endcsname{5}
\expandafter\def\csname psetup@proto-b.gsm8k.task\endcsname{GSM8K}
\expandafter\def\csname psetup@proto-b.he.max-tokens\endcsname{16,000}
\expandafter\def\csname psetup@proto-b.he.metric\endcsname{Pass@1}
\expandafter\def\csname psetup@proto-b.he.shots\endcsname{0}
\expandafter\def\csname psetup@proto-b.he.task\endcsname{HumanEval}
\expandafter\def\csname psetup@proto-b.ife.max-tokens\endcsname{16,000}
\expandafter\def\csname psetup@proto-b.ife.metric\endcsname{Instruction-level accuracy (strict)}
\expandafter\def\csname psetup@proto-b.ife.shots\endcsname{0}
\expandafter\def\csname psetup@proto-b.ife.task\endcsname{IFEval}
\expandafter\def\csname psetup@proto-b.jee.max-tokens\endcsname{32,000}
\expandafter\def\csname psetup@proto-b.jee.metric\endcsname{Accuracy (JEE score)}
\expandafter\def\csname psetup@proto-b.jee.shots\endcsname{0}
\expandafter\def\csname psetup@proto-b.jee.task\endcsname{JEEBench}
\expandafter\def\csname psetup@proto-b.lcb.max-tokens\endcsname{16,000}
\expandafter\def\csname psetup@proto-b.lcb.metric\endcsname{Pass@1}
\expandafter\def\csname psetup@proto-b.lcb.shots\endcsname{0}
\expandafter\def\csname psetup@proto-b.lcb.task\endcsname{LiveCodeBench (v5)}
\expandafter\def\csname psetup@proto-b.m500.max-tokens\endcsname{32,000}
\expandafter\def\csname psetup@proto-b.m500.metric\endcsname{Accuracy}
\expandafter\def\csname psetup@proto-b.m500.shots\endcsname{0}
\expandafter\def\csname psetup@proto-b.m500.task\endcsname{MATH500}
\expandafter\def\csname psetup@proto-b.mbpp.max-tokens\endcsname{16,000}
\expandafter\def\csname psetup@proto-b.mbpp.metric\endcsname{Pass@1}
\expandafter\def\csname psetup@proto-b.mbpp.shots\endcsname{0}
\expandafter\def\csname psetup@proto-b.mbpp.task\endcsname{MBPP}
\expandafter\def\csname psetup@proto-b.runs\endcsname{3}
\expandafter\def\csname psetup@proto-b.temperature\endcsname{0.7}
\expandafter\def\csname psetup@schedule.100b.batch\endcsname{4.12M}
\expandafter\def\csname psetup@schedule.100b.cooldown\endcsname{4,768}
\expandafter\def\csname psetup@schedule.100b.iterations\endcsname{23,842}
\expandafter\def\csname psetup@schedule.100b.warmup\endcsname{8,334}
\expandafter\def\csname psetup@schedule.300b.batch\endcsname{4.12M}
\expandafter\def\csname psetup@schedule.300b.cooldown\endcsname{14,532}
\expandafter\def\csname psetup@schedule.300b.iterations\endcsname{72,661}
\expandafter\def\csname psetup@schedule.300b.warmup\endcsname{25,000}
\expandafter\def\csname psetup@sft.effective-batch\endcsname{128}
\expandafter\def\csname psetup@sft.gpus-per-node\endcsname{4}
\expandafter\def\csname psetup@sft.gradient-accumulation\endcsname{4}
\expandafter\def\csname psetup@sft.nodes\endcsname{8}
\expandafter\def\csname psetup@sft.per-device-batch\endcsname{1}
\expandafter\def\csname psetup@sft.world-size\endcsname{32}

\providecommand{\povl}[1]{\ifcsname povl@#1\endcsname\csname povl@#1\endcsname\else\textbf{??#1??}\fi}
\expandafter\def\csname povl@items.found\endcsname{1{,}720}
\expandafter\def\csname povl@benchmarks.found\endcsname{seventeen}
\expandafter\def\csname povl@commonsense_qa.items\endcsname{1{,}221}
\expandafter\def\csname povl@commonsense_qa.found\endcsname{670}
\expandafter\def\csname povl@commonsense_qa.left\endcsname{551}
\expandafter\def\csname povl@commonsense_qa.long_sft\endcsname{15}
\expandafter\def\csname povl@commonsense_qa.tulu3_sft\endcsname{650}
\expandafter\def\csname povl@commonsense_qa.tulu3_dpo\endcsname{204}
\expandafter\def\csname povl@commonsense_qa.phase2\endcsname{12}
\expandafter\def\csname povl@commonsense_qa.questions\endcsname{4}
\expandafter\def\csname povl@commonsense_qa.mv_reasoning\endcsname{0}
\expandafter\def\csname povl@math500.items\endcsname{500}
\expandafter\def\csname povl@math500.found\endcsname{213}
\expandafter\def\csname povl@math500.left\endcsname{287}
\expandafter\def\csname povl@math500.long_sft\endcsname{2}
\expandafter\def\csname povl@math500.tulu3_sft\endcsname{1}
\expandafter\def\csname povl@math500.tulu3_dpo\endcsname{0}
\expandafter\def\csname povl@math500.phase2\endcsname{7}
\expandafter\def\csname povl@math500.questions\endcsname{1}
\expandafter\def\csname povl@math500.mv_reasoning\endcsname{211}
\expandafter\def\csname povl@livecodebenchv5.items\endcsname{369}
\expandafter\def\csname povl@livecodebenchv5.found\endcsname{199}
\expandafter\def\csname povl@livecodebenchv5.left\endcsname{170}
\expandafter\def\csname povl@livecodebenchv5.long_sft\endcsname{0}
\expandafter\def\csname povl@livecodebenchv5.tulu3_sft\endcsname{0}
\expandafter\def\csname povl@livecodebenchv5.tulu3_dpo\endcsname{0}
\expandafter\def\csname povl@livecodebenchv5.phase2\endcsname{0}
\expandafter\def\csname povl@livecodebenchv5.questions\endcsname{0}
\expandafter\def\csname povl@livecodebenchv5.mv_reasoning\endcsname{199}
\expandafter\def\csname povl@jeebench.items\endcsname{515}
\expandafter\def\csname povl@jeebench.found\endcsname{172}
\expandafter\def\csname povl@jeebench.left\endcsname{343}
\expandafter\def\csname povl@jeebench.long_sft\endcsname{0}
\expandafter\def\csname povl@jeebench.tulu3_sft\endcsname{0}
\expandafter\def\csname povl@jeebench.tulu3_dpo\endcsname{0}
\expandafter\def\csname povl@jeebench.phase2\endcsname{3}
\expandafter\def\csname povl@jeebench.questions\endcsname{1}
\expandafter\def\csname povl@jeebench.mv_reasoning\endcsname{169}
\expandafter\def\csname povl@openbookqa.items\endcsname{500}
\expandafter\def\csname povl@openbookqa.found\endcsname{162}
\expandafter\def\csname povl@openbookqa.left\endcsname{338}
\expandafter\def\csname povl@openbookqa.long_sft\endcsname{0}
\expandafter\def\csname povl@openbookqa.tulu3_sft\endcsname{0}
\expandafter\def\csname povl@openbookqa.tulu3_dpo\endcsname{0}
\expandafter\def\csname povl@openbookqa.phase2\endcsname{0}
\expandafter\def\csname povl@openbookqa.questions\endcsname{0}
\expandafter\def\csname povl@openbookqa.mv_reasoning\endcsname{162}
\expandafter\def\csname povl@mmlu.items\endcsname{14{,}042}
\expandafter\def\csname povl@mmlu.found\endcsname{79}
\expandafter\def\csname povl@mmlu.left\endcsname{13{,}963}
\expandafter\def\csname povl@mmlu.long_sft\endcsname{9}
\expandafter\def\csname povl@mmlu.tulu3_sft\endcsname{13}
\expandafter\def\csname povl@mmlu.tulu3_dpo\endcsname{3}
\expandafter\def\csname povl@mmlu.phase2\endcsname{13}
\expandafter\def\csname povl@mmlu.questions\endcsname{0}
\expandafter\def\csname povl@mmlu.mv_reasoning\endcsname{62}
\expandafter\def\csname povl@copa.items\endcsname{100}
\expandafter\def\csname povl@copa.found\endcsname{45}
\expandafter\def\csname povl@copa.left\endcsname{55}
\expandafter\def\csname povl@copa.long_sft\endcsname{0}
\expandafter\def\csname povl@copa.tulu3_sft\endcsname{2}
\expandafter\def\csname povl@copa.tulu3_dpo\endcsname{7}
\expandafter\def\csname povl@copa.phase2\endcsname{0}
\expandafter\def\csname povl@copa.questions\endcsname{0}
\expandafter\def\csname povl@copa.mv_reasoning\endcsname{39}
\expandafter\def\csname povl@arc_easy.items\endcsname{2{,}376}
\expandafter\def\csname povl@arc_easy.found\endcsname{36}
\expandafter\def\csname povl@arc_easy.left\endcsname{2{,}340}
\expandafter\def\csname povl@arc_easy.long_sft\endcsname{1}
\expandafter\def\csname povl@arc_easy.tulu3_sft\endcsname{23}
\expandafter\def\csname povl@arc_easy.tulu3_dpo\endcsname{11}
\expandafter\def\csname povl@arc_easy.phase2\endcsname{0}
\expandafter\def\csname povl@arc_easy.questions\endcsname{0}
\expandafter\def\csname povl@arc_easy.mv_reasoning\endcsname{3}
\expandafter\def\csname povl@amc23.items\endcsname{40}
\expandafter\def\csname povl@amc23.found\endcsname{26}
\expandafter\def\csname povl@amc23.left\endcsname{14}
\expandafter\def\csname povl@amc23.long_sft\endcsname{0}
\expandafter\def\csname povl@amc23.tulu3_sft\endcsname{0}
\expandafter\def\csname povl@amc23.tulu3_dpo\endcsname{0}
\expandafter\def\csname povl@amc23.phase2\endcsname{2}
\expandafter\def\csname povl@amc23.questions\endcsname{1}
\expandafter\def\csname povl@amc23.mv_reasoning\endcsname{26}
\expandafter\def\csname povl@aime24.items\endcsname{30}
\expandafter\def\csname povl@aime24.found\endcsname{25}
\expandafter\def\csname povl@aime24.left\endcsname{5}
\expandafter\def\csname povl@aime24.long_sft\endcsname{0}
\expandafter\def\csname povl@aime24.tulu3_sft\endcsname{0}
\expandafter\def\csname povl@aime24.tulu3_dpo\endcsname{0}
\expandafter\def\csname povl@aime24.phase2\endcsname{0}
\expandafter\def\csname povl@aime24.questions\endcsname{0}
\expandafter\def\csname povl@aime24.mv_reasoning\endcsname{25}
\expandafter\def\csname povl@boolq.items\endcsname{3{,}270}
\expandafter\def\csname povl@boolq.found\endcsname{21}
\expandafter\def\csname povl@boolq.left\endcsname{3{,}249}
\expandafter\def\csname povl@boolq.long_sft\endcsname{0}
\expandafter\def\csname povl@boolq.tulu3_sft\endcsname{15}
\expandafter\def\csname povl@boolq.tulu3_dpo\endcsname{3}
\expandafter\def\csname povl@boolq.phase2\endcsname{0}
\expandafter\def\csname povl@boolq.questions\endcsname{4}
\expandafter\def\csname povl@boolq.mv_reasoning\endcsname{0}
\expandafter\def\csname povl@mbpp.items\endcsname{500}
\expandafter\def\csname povl@mbpp.found\endcsname{18}
\expandafter\def\csname povl@mbpp.left\endcsname{482}
\expandafter\def\csname povl@mbpp.long_sft\endcsname{0}
\expandafter\def\csname povl@mbpp.tulu3_sft\endcsname{1}
\expandafter\def\csname povl@mbpp.tulu3_dpo\endcsname{0}
\expandafter\def\csname povl@mbpp.phase2\endcsname{3}
\expandafter\def\csname povl@mbpp.questions\endcsname{1}
\expandafter\def\csname povl@mbpp.mv_reasoning\endcsname{15}
\expandafter\def\csname povl@winogrande.items\endcsname{1{,}267}
\expandafter\def\csname povl@winogrande.found\endcsname{17}
\expandafter\def\csname povl@winogrande.left\endcsname{1{,}250}
\expandafter\def\csname povl@winogrande.long_sft\endcsname{0}
\expandafter\def\csname povl@winogrande.tulu3_sft\endcsname{14}
\expandafter\def\csname povl@winogrande.tulu3_dpo\endcsname{6}
\expandafter\def\csname povl@winogrande.phase2\endcsname{0}
\expandafter\def\csname povl@winogrande.questions\endcsname{0}
\expandafter\def\csname povl@winogrande.mv_reasoning\endcsname{0}
\expandafter\def\csname povl@piqa.items\endcsname{1{,}838}
\expandafter\def\csname povl@piqa.found\endcsname{14}
\expandafter\def\csname povl@piqa.left\endcsname{1{,}824}
\expandafter\def\csname povl@piqa.long_sft\endcsname{0}
\expandafter\def\csname povl@piqa.tulu3_sft\endcsname{4}
\expandafter\def\csname povl@piqa.tulu3_dpo\endcsname{3}
\expandafter\def\csname povl@piqa.phase2\endcsname{0}
\expandafter\def\csname povl@piqa.questions\endcsname{0}
\expandafter\def\csname povl@piqa.mv_reasoning\endcsname{10}
\expandafter\def\csname povl@arc_challenge.items\endcsname{1{,}172}
\expandafter\def\csname povl@arc_challenge.found\endcsname{12}
\expandafter\def\csname povl@arc_challenge.left\endcsname{1{,}160}
\expandafter\def\csname povl@arc_challenge.long_sft\endcsname{0}
\expandafter\def\csname povl@arc_challenge.tulu3_sft\endcsname{8}
\expandafter\def\csname povl@arc_challenge.tulu3_dpo\endcsname{3}
\expandafter\def\csname povl@arc_challenge.phase2\endcsname{0}
\expandafter\def\csname povl@arc_challenge.questions\endcsname{0}
\expandafter\def\csname povl@arc_challenge.mv_reasoning\endcsname{1}
\expandafter\def\csname povl@hellaswag.items\endcsname{10{,}042}
\expandafter\def\csname povl@hellaswag.found\endcsname{10}
\expandafter\def\csname povl@hellaswag.left\endcsname{10{,}032}
\expandafter\def\csname povl@hellaswag.long_sft\endcsname{0}
\expandafter\def\csname povl@hellaswag.tulu3_sft\endcsname{8}
\expandafter\def\csname povl@hellaswag.tulu3_dpo\endcsname{1}
\expandafter\def\csname povl@hellaswag.phase2\endcsname{0}
\expandafter\def\csname povl@hellaswag.questions\endcsname{0}
\expandafter\def\csname povl@hellaswag.mv_reasoning\endcsname{1}
\expandafter\def\csname povl@gsm8k.items\endcsname{1{,}319}
\expandafter\def\csname povl@gsm8k.found\endcsname{1}
\expandafter\def\csname povl@gsm8k.left\endcsname{1{,}318}
\expandafter\def\csname povl@gsm8k.long_sft\endcsname{0}
\expandafter\def\csname povl@gsm8k.tulu3_sft\endcsname{0}
\expandafter\def\csname povl@gsm8k.tulu3_dpo\endcsname{0}
\expandafter\def\csname povl@gsm8k.phase2\endcsname{0}
\expandafter\def\csname povl@gsm8k.questions\endcsname{0}
\expandafter\def\csname povl@gsm8k.mv_reasoning\endcsname{1}
\expandafter\def\csname povl@mv.sft-ot3.m500.full\endcsname{\ensuremath{+41.8}}
\expandafter\def\csname povl@mv.sft-ot3.m500.full.abs\endcsname{41.8}
\expandafter\def\csname povl@mv.sft-ot3.m500.full.ci\endcsname{\ensuremath{[+38.5, +45.1]}}
\expandafter\def\csname povl@mv.sft-ot3.m500\endcsname{\ensuremath{+41.9}}
\expandafter\def\csname povl@mv.sft-ot3.m500.abs\endcsname{41.9}
\expandafter\def\csname povl@mv.sft-ot3.m500.ci\endcsname{\ensuremath{[+37.6, +46.5]}}
\expandafter\def\csname povl@mv.sft-ot3.m500.lo\endcsname{\ensuremath{+37.6}}
\expandafter\def\csname povl@mv.sft-ot3.m500.hi\endcsname{\ensuremath{+46.5}}
\expandafter\def\csname povl@mv.sft-ot3.avg.full\endcsname{\ensuremath{+10.7}}
\expandafter\def\csname povl@mv.sft-ot3.avg.full.abs\endcsname{10.7}
\expandafter\def\csname povl@mv.sft-ot3.avg.full.ci\endcsname{\ensuremath{[+8.2, +13.2]}}
\expandafter\def\csname povl@mv.sft-ot3.avg\endcsname{\ensuremath{+11.0}}
\expandafter\def\csname povl@mv.sft-ot3.avg.abs\endcsname{11.0}
\expandafter\def\csname povl@mv.sft-ot3.avg.ci\endcsname{\ensuremath{[+8.1, +13.9]}}
\expandafter\def\csname povl@mv.sft-ot3.avg.lo\endcsname{\ensuremath{+8.1}}
\expandafter\def\csname povl@mv.sft-ot3.avg.hi\endcsname{\ensuremath{+13.9}}
\expandafter\def\csname povl@exclusion.difference.m500.full\endcsname{\ensuremath{+14.5}}
\expandafter\def\csname povl@exclusion.difference.m500.full.abs\endcsname{14.5}
\expandafter\def\csname povl@exclusion.difference.m500.full.ci\endcsname{\ensuremath{[+10.9, +18.4]}}
\expandafter\def\csname povl@exclusion.difference.m500\endcsname{\ensuremath{+11.5}}
\expandafter\def\csname povl@exclusion.difference.m500.abs\endcsname{11.5}
\expandafter\def\csname povl@exclusion.difference.m500.ci\endcsname{\ensuremath{[+6.3, +16.8]}}
\expandafter\def\csname povl@exclusion.difference.m500.lo\endcsname{\ensuremath{+6.3}}
\expandafter\def\csname povl@exclusion.difference.m500.hi\endcsname{\ensuremath{+16.8}}
\expandafter\def\csname povl@exclusion.difference.avg.full\endcsname{\ensuremath{+5.9}}
\expandafter\def\csname povl@exclusion.difference.avg.full.abs\endcsname{5.9}
\expandafter\def\csname povl@exclusion.difference.avg.full.ci\endcsname{\ensuremath{[+2.2, +9.9]}}
\expandafter\def\csname povl@exclusion.difference.avg\endcsname{\ensuremath{+7.8}}
\expandafter\def\csname povl@exclusion.difference.avg.abs\endcsname{7.8}
\expandafter\def\csname povl@exclusion.difference.avg.ci\endcsname{\ensuremath{[+3.5, +12.1]}}
\expandafter\def\csname povl@exclusion.difference.avg.lo\endcsname{\ensuremath{+3.5}}
\expandafter\def\csname povl@exclusion.difference.avg.hi\endcsname{\ensuremath{+12.1}}
\expandafter\def\csname povl@lang.mv.sft-ot3.full\endcsname{\ensuremath{+0.23}}
\expandafter\def\csname povl@lang.mv.sft-ot3\endcsname{\ensuremath{+0.20}}
\expandafter\def\csname povl@lang.mv.sft-ot3.full.ci\endcsname{\ensuremath{[-0.23, +0.66]}}
\expandafter\def\csname povl@lang.mv.sft-ot3.ci\endcsname{\ensuremath{[-0.21, +0.68]}}
\expandafter\def\csname povl@lang.mv.sft-ot3.lo\endcsname{\ensuremath{-0.21}}
\expandafter\def\csname povl@lang.mv.sft-ot3.hi\endcsname{\ensuremath{+0.68}}
\expandafter\def\csname povl@t4.mv.ot3\endcsname{\ensuremath{+41.9}}
\expandafter\def\csname povl@t4.mv.ot3.full\endcsname{\ensuremath{+41.8}}
\expandafter\def\csname povl@t4.mv.ar\endcsname{\ensuremath{+38.7}}
\expandafter\def\csname povl@t4.mv.ar.full\endcsname{\ensuremath{+38.0}}
\expandafter\def\csname povl@t4.mv.nc\endcsname{\ensuremath{+38.4}}
\expandafter\def\csname povl@t4.mv.nc.full\endcsname{\ensuremath{+38.9}}
\expandafter\def\csname povl@t4.mv.sr\endcsname{\ensuremath{+26.6}}
\expandafter\def\csname povl@t4.mv.sr.full\endcsname{\ensuremath{+24.9}}
\expandafter\def\csname povl@t4.mv.alt.min\endcsname{\ensuremath{+26.6}}
\expandafter\def\csname povl@t4.mv.alt.max\endcsname{\ensuremath{+38.7}}
\expandafter\def\csname povl@t4.ref.max\endcsname{\ensuremath{+1.6}}
\expandafter\def\csname povl@t4.ref.max.who\endcsname{Comma0.1 under Nemotron-Cascade}
\expandafter\def\csname povl@t4.ref.ended.max\endcsname{1.6}
\expandafter\def\csname povl@t4.n\endcsname{twenty}
\expandafter\def\csname povl@comparisons.n\endcsname{691}
\expandafter\def\csname povl@calls.phase2.table2.avg\endcsname{zero}
\expandafter\def\csname povl@maxchange.phase2.table2.avg\endcsname{1.39}
\expandafter\def\csname povl@calls.phase2.table2.m500\endcsname{one}
\expandafter\def\csname povl@maxchange.phase2.table2.m500\endcsname{2.29}
\expandafter\def\csname povl@calls.phase2.exclusion\endcsname{zero}
\expandafter\def\csname povl@maxchange.phase2.exclusion\endcsname{3.04}
\expandafter\def\csname povl@calls.table4.table4.m500\endcsname{one}
\expandafter\def\csname povl@maxchange.table4.table4.m500\endcsname{1.93}
\expandafter\def\csname povl@calls.factorial.front-loading\endcsname{zero}
\expandafter\def\csname povl@maxchange.factorial.front-loading\endcsname{1.84}
\expandafter\def\csname povl@calls.factorial.permissiveness\endcsname{five}
\expandafter\def\csname povl@maxchange.factorial.permissiveness\endcsname{1.61}
\expandafter\def\csname povl@calls.factorial.interaction\endcsname{one}
\expandafter\def\csname povl@maxchange.factorial.interaction\endcsname{1.02}
\expandafter\def\csname povl@calls.language.change.avg\endcsname{eight}
\expandafter\def\csname povl@maxchange.language.change.avg\endcsname{0.45}
\expandafter\def\csname povl@calls.language.frontloading.avg\endcsname{one}
\expandafter\def\csname povl@maxchange.language.frontloading.avg\endcsname{0.46}
\expandafter\def\csname povl@calls.language.change.tasks\endcsname{seven}
\expandafter\def\csname povl@maxchange.language.change.tasks\endcsname{5.64}
\expandafter\def\csname povl@calls.language.frontloading.tasks\endcsname{eleven}
\expandafter\def\csname povl@maxchange.language.frontloading.tasks\endcsname{5.82}
\expandafter\def\csname povl@calls.factorial\endcsname{six}
\expandafter\def\csname povl@calls.language.avg\endcsname{nine}
\expandafter\def\csname povl@maxchange.language.avg\endcsname{0.46}
\expandafter\def\csname povl@maxchange.phase2.m500\endcsname{2.3}
\expandafter\def\csname povl@fl.post.n\endcsname{sixteen}
\expandafter\def\csname povl@fl.post.min\endcsname{\ensuremath{+12.5}}
\expandafter\def\csname povl@fl.post.max\endcsname{\ensuremath{+16.4}}
\expandafter\def\csname povl@corpus.alt.min\endcsname{46.0}
\expandafter\def\csname povl@corpus.alt.max\endcsname{66.4}
\expandafter\def\csname povl@corpus.ot3.math\endcsname{97.8}
\expandafter\def\csname povl@corpus.ot3.all\endcsname{80.6}
\expandafter\def\csname povl@tokens.min\endcsname{0.88B}
\expandafter\def\csname povl@tokens.max\endcsname{2.20B}
\expandafter\def\csname povl@tokens.ot3.truncated\endcsname{62.4}
\expandafter\def\csname povl@tokens.ot3.unfinished\endcsname{62.7}
\expandafter\def\csname povl@tokens.ar.ended\endcsname{95.5}
\expandafter\def\csname povl@tokens.nc.ended\endcsname{96.8}

\title{Strong Post-Training from Permissive, Reasoning-Dominant, Web-Scale Pretraining}

\author{%
  \textbf{Ali Elganzory\textsuperscript{1,4}\thanks{Equal contribution, listed in alphabetical order of first name.} \quad
  Harsh Raj\textsuperscript{2,3,4,5}\footnotemark[1] \quad
  Marianna Nezhurina\textsuperscript{2,3,4,5}\footnotemark[1]} \\
  \textbf{Victor May\textsuperscript{4,6}\footnotemark[1] \quad
  Van Khue Nguyen\textsuperscript{4,7} \quad
  David Salinas\textsuperscript{1,4,5,8}} \\
  \textbf{Huu Nguyen\textsuperscript{3,4,5,6} \quad
  Jenia Jitsev\textsuperscript{2,3,4,5}} \\[0.6em]
  \textsuperscript{1}University of Freiburg \quad
  \textsuperscript{2}LAION \\
  \textsuperscript{3}Juelich Supercomputing Center (JSC), Research Center Juelich (FZJ) \\
  \textsuperscript{4}Open-$\Psi$ (Open-Sci) Collective \quad
  \textsuperscript{5}OpenEuroLLM team \\
  \textsuperscript{6}Ontocord \quad
  \textsuperscript{7}\'Ecole Polytechnique \quad
  \textsuperscript{8}ELLIS Institute T\"ubingen
}

\begin{document}

\maketitle
\setcounter{footnote}{0} 

\begin{abstract}
Can front-loading instruction and reasoning data into pre-training make permissive-first pretraining competitive with traditional non-permissive mixtures after post-training? We compare 1.7B-parameter models pretrained on 300B tokens under a fixed recipe across four pre-training datasets, of which two are permissive. We first look at Tulu3 SFT and DPO, where such enrichment via front-loading improves reasoning and instruction scores in every pre-training dataset. At matched pretraining compute, both enriched permissive mixtures outperform the tested unenriched non-permissive references on the reasoning-and-instruction suite. At 16K context, they also score above both enriched non-permissive references. We then perform further reasoning SFT on the Tulu3 SFT checkpoints using the same 30K samples OpenThoughts3 dataset. Enriched models from both permissive and non-permissive pre-training datasets achieve substantial further gains on math/code/reasoning. Without front-loading, reasoning SFT outcome strongly drops for all pre-training datasets. Additional controls on MixtureVitae as a permissive mixture show that excluding the OpenThoughts3 reasoning traces data from pretraining reduces strongly subsequent post-training gain on reasoning evals. The beneficial front-loading effect is not restricted to OpenThoughts3 - similar gains are obtained when using other reasoning corpora for post-training. While front-loading reasoning/instruct boosts math/code/reasoning capabilities in post-training for both permissive and non-permissive pre-training mixtures, the permissive mixtures still show gap on general language understanding evals. These results establish front-loading reasoning and instruction data as a route to strong post-training under permissive data constraint and show that pretraining composition strongly determines the effectiveness of successive post-training. Code, evaluation records, and checkpoints are public.\footnote{
Code: \url{https://github.com/MixtureVitae/permissive-post-train}.
The Reproducibility Statement at the start of the appendix links the
evaluation records and the checkpoints.}
\end{abstract}

\section{Introduction}
\label{sec:intro}
Open alternatives to closed frontier foundation models have improved steadily, in released weights (Llama~\cite{touvron2023llama}, Qwen~\cite{bai2023qwen}) and in open pretraining datasets such as RedPajama~\cite{weber2024redpajama} and DCLM~\cite{li2024datacomplm}, and fully reproducible pipelines now combine open pretraining (Olmo~\cite{groeneveld2024olmo}) with open post-training (Tulu~\cite{lambert2024tulu}). Efforts such as CommonPile~\cite{kandpal2025commonpilev018tb} build pretraining corpora from public-domain and openly licensed text. Recent work, including CommonPile, MixtureVitae~\cite{nguyen2026mixturevitae} and SYNTH~\cite{synthpleias2025}, reports increasingly competitive base model performance, but whether permissive base models keep up after post-training has not been measured.

We answer this question with a controlled comparison in which the pretraining recipe and subsequent training procedures are held fixed across mixtures. We use \emph{enrichment} to mean including a designated package of data containing instruction and reasoning examples in a pretraining mixture. We refer to sampling from that package alongside the other sources throughout pretraining as \emph{front-loading}. Our main experiments use 1.7B-parameter models pretrained on 300B tokens, comparing the permissive-first MixtureVitae mixture, which enriches pretraining with instruction and reasoning data~\cite{akter2025front}, with reference corpora under the same architecture, tokenizer, and training budget. Phase~1 evaluates instruction alignment with Tulu3 supervised fine-tuning and DPO. In the main Phase~2 comparison, each model undergoes reasoning SFT on the same 30K-example OpenThoughts3 dataset, starting from its own Tulu3 SFT checkpoint, to measure how much it gains from the same small post-training budget. More heavily pretrained open-weight models provide additional, uncontrolled references.

After Phase~1, MixtureVitae outperforms the original reference mixtures, which lack this enrichment, on the reasoning and instruction-following suite. Phase 2 reveals a sharper difference in their response to further training: the same reasoning SFT procedure produces large mathematical gains for MixtureVitae but little or no mathematical improvement for these reference mixtures. The comparison therefore concerns not only the quality of the post-trained models, but also how much their different pretraining histories allow them to benefit from a subsequent reasoning SFT run.

We investigate this response with complementary interventions on pretraining and post-training. Removing the OpenThoughts3 source from MixtureVitae pretraining substantially reduces the gain from the otherwise identical reasoning SFT procedure. Conversely, replacing OpenThoughts3 at post-training with alternative reasoning corpora still produces large mathematical gains on the intact MixtureVitae model. The response is thus sensitive to pretraining composition, but is not confined to using OpenThoughts3 again at post-training.

MixtureVitae is both reasoning-enriched and permissively sourced, however, so these comparisons alone do not establish how competitive it remains against enriched references. We therefore cross four web pre-training datasets, two of them permissive, with the inclusion or exclusion of the same instruction and reasoning subset, at the full web-scale 300B-token pretraining budget (larger than usual scales used for comparisons). Enrichment improves post-trained reasoning in all four pre-training datasets, and with the subset in every mixture both permissive mixtures reach competitive reasoning scores after instruction alignment, although a gap in general language understanding remains for both. MixtureVitae is therefore not the only permissive mixture that supports strong post-training. Under the same reasoning SFT procedure, the three enriched reference mixtures also gain substantially, and in each pre-training dataset enrichment turns a decline into a large gain.


These results extend prior work on how reasoning-rich pretraining and mid-training shape subsequent learning~\cite{akter2025front,runwal2026prism,zhang2026interplay} by testing strong post-training under a permissive-first sourcing constraint: \textbf{ (i) Strong post-training under permissive-first sourcing.} At matched pretraining compute, MixtureVitae outperforms the original reference mixtures after post-training on Tulu3 and expands gains further after a 30K-example reasoning SFT. \textbf{ (ii) Front-loading across pre-training datasets.} A full-budget factorial shows that front-loading same instruction and reasoning subset improves reasoning post-training in all four pre-training datasets, with competitive reasoning obtained also when starting from permissive pre-training mixtures. Through reasoning SFT, the three enriched reference mixtures gain substantially, and in each pre-training dataset enrichment turns a decline into a large gain. \textbf{ (iii) Pre-training composition determines post-training receptivity.} Excluding the OpenThoughts3 source from pretraining reduces MixtureVitae's gain from the SFT run, while three other reasoning corpora also produce large broad gains in post-training if OpenThoughts 3 is front-loaded.

%
The base, long-context, SFT, DPO, and reasoning post-trained checkpoints are public, with the evaluation records and the pipeline that regenerates every table and figure (\hyperref[app:reproducibility]{Reproducibility Statement}).

\section{Methods and experimental setup}
\label{sec:methods}


\subsection{Pretraining recipe and base models}
\label{sec:methods-opensciref}
\label{sec:methods-models}
The bases of our main comparisons are 1.7B decoder transformers pretrained on 300B tokens under the \texttt{open-sci-ref} protocol~\cite{nezhurina2025opensciref}, an open and reproducible reference recipe. It fixes the architecture, tokenizer, optimizer, learning rate schedule, batch size, and total training tokens, so that bases trained under it differ only in their pretraining data (hyperparameters in Appendix~\ref{app:hyperparams}). Each base also has a 16K context variant (Section~\ref{sec:methods-posttrain}), for example MV and MV-16K, unless stated otherwise. The bases enter three comparisons.

\textbf{Original mixture comparison.} Our default base, MV, is pretrained on MixtureVitae~\cite{nguyen2026mixturevitae}. Its matched-compute references, the original reference mixtures, are pretrained on four widely used pretraining corpora without the instruction and reasoning subset of MixtureVitae: Nemotron-CC-HQ~\cite{su2025nemotroncctransformingcommoncrawl} (the strongest pretraining dataset identified in the \texttt{open-sci-ref} evaluation), FineWeb-Edu~\cite{penedo2024fineweb}, DCLM~\cite{li2024datacomplm} and CommonPile v0.1~\cite{kandpal2025commonpilev018tb} (denoted Comma0.1, which is permissively licensed like MV but has no instruction and reasoning subset of its own). All of them also have a 16K variant.

\label{sec:methods-factorial}
\textbf{Front-loading factorial.} MixtureVitae is not the only reasoning-enriched mixture in this study. To separate what the mixture contains from where its web text comes from, we train a $4 \times 2$ factorial of bases. The first factor is the pre-training dataset supplying the web text, at four levels: two that carry the permissive constraint, the curated web portion of MixtureVitae and CommonPile v0.1 (Comma0.1), and the two non-permissive references Nemotron-CC-HQ and FineWeb-Edu. The second factor is front-loading, namely whether the same MixtureVitae instruction and reasoning subset is present in the pre-training mixture (as in~\cite{akter2025front}). Pretraining is a single stage in which every example is sampled at random from the mixture, so the subset has no curriculum of its own. The three enriched reference mixtures all give the subset \psetup{fl.share.ref}\% of their tokens, close to its \psetup{fl.share.mv}\% in MixtureVitae, which makes the front-loading effect comparable between them. It holds 175B tokens of mathematics, code, reasoning traces and other instruction data (Appendix~\ref{app:subset}). Every arm is trained for the full 300B tokens, so the MixtureVitae arm without the subset repeats part of its remaining data. All eight bases pass through the same long context extension and Phase 1. MixtureVitae's enriched arm is the main MV model, so the study adds three enriched reference mixtures: the permissive Comma0.1 and the non-permissive Nemotron-CC-HQ and FineWeb-Edu. The main Phase~2 comparison (Section~\ref{sec:phase2}) uses MV and the original reference mixtures. The three enriched reference mixtures, and a Nemotron-CC-HQ control without front-loading, also go through Phase~2.

\textbf{OpenThoughts3 exclusion.} To measure the contribution of the OpenThoughts3 source to subsequent gains from reasoning SFT, we compare MV with a variant pretrained without that source and nothing else changed (OT3-excluded MV, which keeps the rest of its instruction and reasoning data), and give both bases the same Phase~2 reasoning SFT procedure.

\textbf{External open weights references.} SmolLM2 1.7B~\cite{allal2025smollm2}, Qwen2.5 1.5B~\cite{qwen25tr} and Qwen3 1.7B~\cite{qwen3tr} are released models with their own recipes, pretrained on \psetup{budget.smollm2.ratio.whole}, \psetup{budget.qwen25.ratio.whole} and \psetup{budget.qwen3.ratio.whole} times as many tokens as our bases. They are higher-compute references outside the controlled comparison. SmolLM2 (8K native context) is passed through our 16K extension before post-training, while Qwen2.5 and Qwen3 (both 32K) are post-trained as released.

Two auxiliary sets of MV bases, a 0.4B model compared with Baguettotron~\cite{synthpleias2025} and three 1.7B variants at 100B tokens for mixture composition ablations, are described in Appendices~\ref{app:smallscale} and~\ref{app:mixture100b}.

\subsection{Post-training pipeline}
\label{sec:methods-posttrain}

\begin{figure}[ht]
\centering
\includegraphics[width=0.8\linewidth]{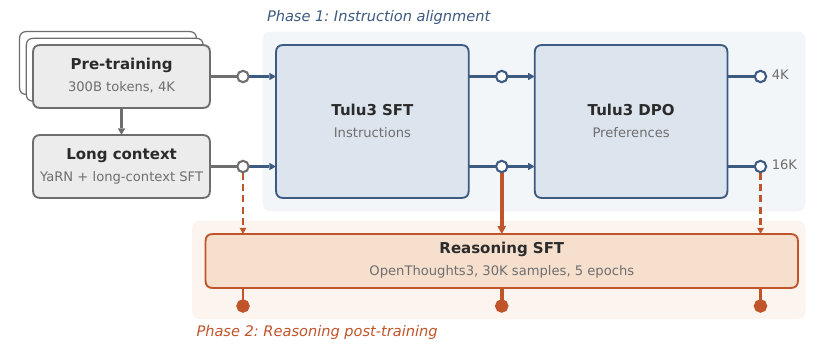} 
\caption{\textbf{Post-training pipeline}. Circles denote checkpoints. Each base is extended from 4K to 16K context with YaRN and one epoch of fine-tuning. Phase~1 applies Tulu3 SFT and then DPO to the 4K base and to its 16K extension, which gives six checkpoints: base, SFT and DPO at 4K and 16K. Phase~2 applies reasoning SFT on a 30K-sample subset of OpenThoughts3, only from 16K checkpoints. The solid line is the main comparison, which starts from the SFT checkpoint. The dashed lines are two controls that start from the 16K extended checkpoint (without Tulu3) and from the DPO checkpoint.}
\label{fig:pipeline}
\end{figure}

Post-training has two phases, with data and recipe identical across models within each phase. Phase~1 covers the bases of the original comparison, the factorial and the external references, and Phase~2 starts from selected 16K checkpoints (Section~\ref{sec:phase2}). Figure~\ref{fig:pipeline} gives an overview.

\textbf{Long context extension.} Each base is extended from 4K to 16K tokens with YaRN~\cite{peng2023yarn} and one epoch of full fine-tuning on long context instruction data (SeaLong~\cite{li2024sealong} and LongAlign~\cite{bai2024longalign}) mixed with short conversational data (SmolTalk~\cite{allal2025smollm2}). Appendix~\ref{app:longctx} gives the settings. The same recipe is applied identically to MV and to every 1.7B reference base before Phase 1 post-training, so that long context behavior is attributable to the base and not to recipe differences.

\textbf{Phase 1: Instruction alignment (Tulu3 SFT + DPO).} We apply the first two stages of the Tulu3~\cite{lambert2024tulu} recipe, SFT and DPO, and omit its third stage, reinforcement learning with verifiable rewards (RLVR). The supervised fine-tuning stage uses the Tulu3 SFT mixture, which combines public and synthetic instruction, math, code, and safety data. The preference optimization stage uses DPO~\cite{rafailov2023direct} on Tulu3's preference data. Both stages use the learning rates, batch sizes and epochs of the Tulu3 recipe without model-specific tuning, and DPO uses $\beta = \psetup{post.dpo.beta}$ with the standard sigmoid loss, without Tulu3's length normalization (Appendix Table~\ref{tab:ot30k_sft_hyperparams}). The 16K checkpoints are post-trained with the same \psetup{post.sft.max-length}-token SFT and \psetup{post.dpo.max-length}-token DPO sequences as the 4K ones. Tulu3 SFT computes the loss on prompt and response tokens, unlike the response-only loss of Phase~2, and Appendix~\ref{sec:masking_analysis} compares response-only masking for Phase~1. We use the historically filtered Tulu3 datasets, and Section~\ref{sec:methods-decontam} documents the residual overlap and the filtering coverage.

\textbf{Phase 2: Reasoning post-training (OpenThoughts3).} Starting from each model's Phase 1 SFT checkpoint, we further train for 5 epochs on a uniformly sampled 30K sample subset of OpenThoughts3 (OT3)~\cite{guha2025openthoughts} following the OT3 medium hyperparameter set. 
For MV, we also run the same reasoning SFT procedure from the DPO checkpoint and, without Tulu3, from the 16K extended checkpoint, as controls.


\subsection{Benchmarks and evaluation}
\label{sec:methods-bench}

\textbf{Reasoning and instruction-following suite (primary).} This suite targets the capabilities that post-training is meant to improve. We report accuracy on AIME24~\cite{aime2024}, AIME25~\cite{aime2025}, AMC23~\cite{maa2023amc}, GSM8K~\cite{cobbe2021training} and MATH500~\cite{hendrycks2021math} for math reasoning; HumanEval~\cite{chen2021evaluating}, LiveCodeBench~\cite{jain2024livecodebench}, and MBPP~\cite{austin2021program} for code; GPQA-Diamond~\cite{rein2024gpqa} and JEEBench~\cite{arora2023have} for science and knowledge-intensive question answering; and IFEval~\cite{zhou2023instruction} for instruction following. Decoding and few-shot settings follow the OpenThoughts3 evaluation protocol~\cite{guha2025openthoughts} and are summarized in Table~\ref{tab:eval-settings-A}.

\textbf{Language understanding suite (secondary).}
\label{sec:lang_bench}
We assess whether post-training degrades general language capabilities, following the evaluation strategy of MixtureVitae~\cite{nguyen2026mixturevitae}. All standard language evaluations are run with the LM Evaluation Harness~\citep{eval-harness} on a fixed suite of recognized downstream benchmarks: MMLU~\citep{hendrycks2020measuring}, HellaSwag~\citep{zellers2019hellaswag}, CommonsenseQA~\citep{talmor2019commonsenseqa}, ARC Challenge and Easy~\citep{clark2018think}, PIQA~\citep{bisk2020piqa}, BoolQ~\citep{clark2019boolq}, Winogrande~\citep{sakaguchi2020winogrande}, OpenBookQA~\citep{mihaylov2018openbookqa}, COPA~\citep{copa}, and LAMBADA~\citep{paperno2016lambada}. Few-shot counts for each task are given in Table~\ref{tab:eval_settings_general}.

\textbf{Evaluation protocols and uncertainty.} Phase 1 and the factorial are evaluated under one fixed generation budget with three decoding seeds (42, 1234, 2025), reported as mean$_{\pm\text{SD}}$; Appendix Table~\ref{tab:eval-settings-A} gives the settings. The seeds measure how much repeated evaluation of one checkpoint varies, not how much a result varies between training runs, which these results do not estimate (Appendix~\ref{app:stats}). The reasoning post-training experiments of Sections~\ref{sec:phase2} and~\ref{sec:receptivity} use the reasoning generation budget of Appendix Table~\ref{tab:eval-settings-B}, sampled at temperature \psetup{proto-b.temperature} with three runs and reported as mean$_{\pm\text{SD}}$ over the runs, so their scores are changes measured against a starting checkpoint re-evaluated under the same protocol rather than values directly comparable with Phase 1. For comparisons on the suite average, we report pointwise 95\% paired item-level bootstrap confidence intervals and adjust two-sided $p$-values within each stated comparison family using Benjamini--Hochberg. Appendix~\ref{app:stats} gives the method and the number of bootstrap replicates. The suite average is the unweighted mean of the eleven tasks, and reweighting its domains changes neither MV's lead after Phase 1 nor the front-loading effect (Tables~\ref{tab:stat-summary} and~\ref{tab:domain_robustness}), and Phase 2's changes are reported by domain (Appendix Table~\ref{tab:phase2_domain_changes}). AIME24, AIME25 and AMC23 contain 30 to 40 items, so single-benchmark differences on them are descriptive and we do not draw conclusions from them alone.

\subsection{Benchmark overlap and robustness}
\label{sec:methods-decontam}

We assess training--evaluation overlap using 13-gram matching with the default configuration of corpus-assay~\cite{May_corpus-assay_benchmark_contamination_2026} and exact matching against the benchmark items used in our evaluations, auditing the post-training datasets and MV's pretraining reasoning sources within the coverage specified in Appendix~\ref{app:decontam}. The audit identifies substantial overlap on several benchmarks: \povl{commonsense_qa.tulu3_sft}/\povl{commonsense_qa.items} CommonsenseQA items occur in the Tulu3 SFT data, and MV's pretraining reasoning pool matches \povl{math500.mv_reasoning}/\povl{math500.items} MATH500, \povl{aime24.mv_reasoning}/\povl{aime24.items} AIME24 and \povl{livecodebenchv5.mv_reasoning}/\povl{livecodebenchv5.items} LiveCodeBench problems. We therefore complement scores on complete benchmarks with sensitivity analyses that exclude a common set of identified items from every compared checkpoint wherever item-level outcomes are available. On MATH500, excluding \povl{math500.found} identified items leaves \povl{math500.left} problems: MV's SFT$\to$OT3 gain remains \povl{mv.sft-ot3.m500} points \povl{mv.sft-ot3.m500.ci}, compared with \povl{mv.sft-ot3.m500.full} on the full benchmark. The OT3-source exclusion still reduces the subsequent gain, and all three alternative reasoning corpora retain substantial mathematical gains on the same subset. Appendix~\ref{app:decontam} reports the overlap counts, the audit coverage and every comparison, including changes in significance.

\section{Experiments and results}
\label{sec:experiments}

We organize the results around the two post-training phases of Section~\ref{sec:methods-posttrain}. Section~\ref{sec:phase1} reports Phase 1, where the Tulu3 recipe is applied to every base. Section~\ref{sec:factorial} then reports the central result of this work, the controlled comparison in which the same instruction and reasoning subset is added to, or left out of, four pre-training datasets. Section~\ref{sec:phase2} reports Phase 2, the reasoning post-training stage that separates the mixtures most sharply, and Section~\ref{sec:receptivity} measures how sensitive MV's response is to pretraining composition and to the data for reasoning SFT.

\subsection{Phase 1: Tulu3 SFT and DPO post-training}
\label{sec:phase1}
\label{sec:zoo}

\paragraph{Math, code, and instruction following.}
Table~\ref{tab:phase1_zoo} summarizes Phase 1 on the primary reasoning and instruction-following suite of Section~\ref{sec:methods-bench}. \emph{In the original mixture comparison, MV-16K has the highest matched-compute suite average at every stage}: it averages \pzoo{mv.16k.base.avg} as a base model, \pzoo{mv.16k.sft.avg} after Tulu3 SFT, and \pzoo{mv.16k.dpo.avg} after DPO. The original reference mixtures stay far behind after the identical pipeline, at \pzoo{comma.16k.dpo.avg} for Comma0.1, \pzoo{nemotron.16k.dpo.avg} for Nemotron-CC-HQ, \pzoo{fineweb.16k.dpo.avg} for FineWeb-Edu, and \pzoo{dclm.16k.dpo.avg} for DCLM. Comma0.1 is the informative reference among the matched-compute models, since it is permissively licensed but is not enriched with instruction and reasoning data, and it lands with the other references rather than with MV. Enriched with the same subset it does not: it is then ahead of MV at 4K and level with MV-16K after SFT and DPO (Section~\ref{sec:factorial}).

\begin{table}[t]
\caption{\textbf{Phase~1 results for all models.} Benchmark columns are the endpoint after Tulu3 SFT$\to$DPO, and the last three columns give the eleven-task suite average before Tulu3 and after each stage. MixtureVitae and Comma0.1 are permissive. Matched-compute models and SmolLM2 are at 16K context, Qwen2.5 and Qwen3 at their released context. Scores are on the full benchmarks, which include items identified in the training data (Section~\ref{sec:methods-decontam}), so they are not uniformly held-out estimates. Protocol~A (Appendix Table~\ref{tab:eval-settings-A} defines the abbreviations), means over three decoding seeds, with suite average SD $\le$ 0.7. Appendix Table~\ref{tab:phase1_zoo_full} gives SDs and both context lengths.}
\label{tab:phase1_zoo}
\centering
\footnotesize
\setlength{\tabcolsep}{2pt}
\begin{tabular*}{\linewidth}{@{\extracolsep{\fill}}l*{14}{c}@{}}
\toprule
 & \multicolumn{5}{c}{Mathematics} & \multicolumn{3}{c}{Code} & \multicolumn{2}{c}{Science/QA} & IF & \multicolumn{3}{c}{Suite average} \\
\cmidrule(lr){2-6}\cmidrule(lr){7-9}\cmidrule(lr){10-11}\cmidrule(lr){12-12}\cmidrule(l){13-15}
Model & A24 & A25 & AMC & M500 & GSM8K & HE & LCB & MBPP & GPQA & JEE & IFE & Base & SFT & DPO \\
\midrule
\multicolumn{15}{@{}l}{\textit{Matched compute, 300B tokens}} \\
MixtureVitae & 3.3 & 1.1 & 17.5 & 37.0 & 52.6 & 52.6 & 9.4 & 40.3 & 23.4 & 6.2 & 52.6 & 29.1 & 26.6 & 26.9 \\
Comma0.1 & 0.0 & 0.0 & 2.5 & 2.1 & 6.7 & 17.1 & 0.0 & 25.9 & 23.4 & 5.1 & 48.8 & 11.1 & 11.7 & 12.0 \\
Nemotron-CC-HQ & 0.0 & 0.0 & 2.5 & 2.5 & 7.7 & 5.3 & 0.0 & 5.3 & 23.4 & 1.7 & 43.3 & 7.8 & 8.1 & 8.3 \\
FineWeb-Edu & 0.0 & 3.3 & 0.0 & 3.3 & 9.2 & 4.9 & 0.1 & 2.5 & 23.9 & 2.7 & 40.7 & 8.3 & 7.7 & 8.2 \\
DCLM & 0.0 & 0.0 & 0.0 & 1.4 & 7.1 & 6.1 & 0.0 & 4.9 & 25.8 & 1.1 & 44.1 & 7.5 & 8.1 & 8.2 \\
\addlinespace
\multicolumn{15}{@{}l}{\textit{External references, 11--36T tokens, uncontrolled}} \\
SmolLM2 1.7B & 0.0 & 0.0 & 3.3 & 9.6 & 33.8 & 32.3 & 3.2 & 36.9 & 26.3 & 5.4 & 54.9 & 16.8 & 18.2 & 18.7 \\
Qwen2.5 1.5B & 2.2 & 0.0 & 10.0 & 21.2 & 40.4 & 55.7 & 3.3 & 44.5 & 27.9 & 8.0 & 58.6 & 9.9 & 23.4 & 24.7 \\
Qwen3 1.7B & 0.0 & 0.0 & 8.3 & 31.2 & 69.8 & 67.7 & 4.1 & 54.7 & 31.3 & 13.3 & 64.9 & 30.7 & 31.5 & 31.4 \\
\bottomrule
\end{tabular*}
\end{table}

\paragraph{The 16K Tulu3 reasoning drop.}
Table~\ref{tab:phase1_zoo} also shows a phenomenon that Phase 2 returns to. MV-16K is strongest before Phase 1, at \pzoo{mv.16k.base.avg} against \pzoo{mv.4k.base.avg} at 4K, and Tulu3 SFT lowers the reasoning suite average to \pzoo{mv.16k.sft.avg}; DPO recovers part of the loss to \pzoo{mv.16k.dpo.avg} but does not restore the base level. The jump to 16K comes from the extension recipe of Section~\ref{sec:methods-posttrain}: besides YaRN, it trains one epoch on instruction data: SmolTalk conversations and long-context instruction examples. Every base shown at both context lengths gains from it, MV the most (Appendix Table~\ref{tab:phase1_zoo_full}), so the 16K checkpoint is already lightly instruction-tuned. The Tulu3 drop is therefore a drop from that checkpoint rather than from an untouched base, and the resulting MV checkpoints still outperform every original reference mixture by more than a factor of two. Phase 2 tests whether the lost performance can be recovered (Section~\ref{sec:phase2}), which does not by itself identify the cause of the decline.

\subsection{Front-loading across pre-training datasets}
\label{sec:factorial}
\label{sec:ablations}

\begin{figure}[t]
\centering
\includegraphics[width=1\linewidth]{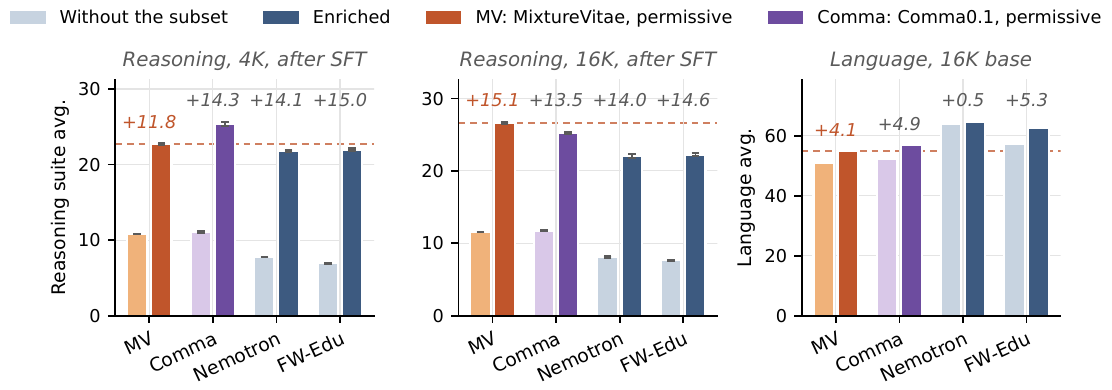}
\caption{\textbf{Front-loading instruction and reasoning data drives the post-training reasoning gain for every pre-training dataset.} Each pair of bars is one pre-training dataset without and with the instruction and reasoning subset in pretraining, and the number above it is the front-loading effect. Nemotron is Nemotron-CC-HQ and FW-Edu is FineWeb-Edu, both non-permissive. The dashed line marks MV's enriched value. The reasoning panels give the suite average after Tulu3 SFT, with the standard deviation over three decoding seeds. The language panel gives the 16K extended checkpoints before Tulu3, at one seed for selecting prompt examples (intervals in Appendix Table~\ref{tab:contrasts_language}). Appendix Table~\ref{tab:factorial} gives every stage, and Appendix~\ref{app:decontam} the contrasts without the identified overlaps.}
\label{fig:factorial}
\end{figure}

\paragraph{Front-loading instruction and reasoning data improves post-training reasoning for every pre-training dataset.}
Phase 1 compares mixtures that differ in two ways at once: MixtureVitae is permissively sourced \emph{and} enriched with instruction and reasoning data. The $4 \times 2$ design of Section~\ref{sec:methods-factorial} varies the two factors separately (Figure~\ref{fig:factorial}, Appendix Table~\ref{tab:factorial}). Adding the instruction and reasoning subset to the pretraining mixture raises the reasoning suite average in all \pfl{fl.n.word} combinations of pre-training dataset, context length and stage, by \pfl{fl.min} to \pfl{fl.max} points, with every interval excluding zero (\pfl{fl.q}, Appendix Table~\ref{tab:contrasts}). Tulu3 contains instruction, mathematics, and code data of its own, but it does not substitute for the subset in pretraining: Phase 1 narrows the effect in every case but one and closes it in none (Appendix Table~\ref{tab:contrasts}). A 100B-token ablation points the same way: removing the subset from MixtureVitae leaves the post-trained model well below the full mixture, while removing its curated web subset leaves it level with or ahead of the full mixture (Appendix~\ref{app:mixture100b}). The benefit of enrichment persists after excluding identified benchmark overlaps (Appendix~\ref{app:decontam}).

\paragraph{At matched enrichment, the permissive datasets reach competitive reasoning scores after post-training.}
With the subset in every mixture, both permissive pre-training datasets lead both non-permissive ones at 16K after SFT and after DPO, by \pfl{perm.16k.post.min} to \pfl{perm.16k.post.max} points (\pfl{perm.16k.post.q}), also without the identified overlaps, under which some other pre-training dataset contrasts and interactions change significance. The only comparison a non-permissive pre-training dataset wins is against MixtureVitae's 4K pretrained base, before post-training. Appendix Table~\ref{tab:contrasts} gives every estimate, interval and $q$-value on the full benchmarks, and Appendix~\ref{app:decontam} reports both analyses.

\paragraph{Front-loading gains are broad, while the language gap persists.}
Averaged over the four pre-training datasets at 16K after SFT, enrichment is worth \pfl{dom.code.16k.sft} points on code, \pfl{dom.math.16k.sft} on mathematics, \pfl{dom.instruction.16k.sft} on instruction following, and \pfl{dom.science.16k.sft} on science and knowledge-intensive question answering. Instruction following improves in all \pfl{ifeval.post.n.word} post-training combinations. At 16K after SFT, the front-loading effects and the pre-training dataset contrasts stay positive under an equal-domain average and with any one domain left out (Appendix Table~\ref{tab:domain_robustness}). General language understanding behaves differently. On the 16K extended checkpoints, before Tulu3, enrichment raises the language average of every pre-training dataset except Nemotron-CC-HQ, whose change cannot be told from zero, and at matched front-loading the permissive pre-training datasets remain \pfl{lang.gap.16k.min} to \pfl{lang.gap.16k.max} points behind (\langci{fl.permissiveness.16k.qmax}, Figure~\ref{fig:factorial}, right, and Appendix Table~\ref{tab:contrasts_language}). Seven of its eight arms go through the reasoning SFT on OpenThoughts3 of Phase~2, all but MixtureVitae without the subset (Section~\ref{sec:phase2}), and its language comparisons cover the base checkpoints only.

\subsection{Phase 2: OpenThoughts3 reasoning post-training}
\label{sec:phase2}

\paragraph{MV gains under the controlled reasoning SFT on OpenThoughts3.}
Every model undergoes SFT on the same 30K-sample OpenThoughts3 dataset, starting from its own Tulu3 SFT checkpoint (Table~\ref{tab:phase2_endpoints}, Appendix Table~\ref{tab:phase2_change_intervals}). MV's suite average rises from \ptwo{mv.sft.avg} to \ptwo{mv.sft-ot3.avg}, a gain of \ptwoan{mv.sft-ot3.change.avg} points \ptwoan{mv.sft-ot3.change.avg.ci}, while the original reference mixtures change by \ptwoan{range.matched.sft-ot3.change.avg.min} to \ptwoan{range.matched.sft-ot3.change.avg.max} points, every interval below zero. MV's MATH500 gain holds without the identified items (Section~\ref{sec:methods-decontam}).

\paragraph{Front-loading reasoning data into pre-training strongly and broadly improves reasoning post-training.}
Starting from the factorial's Tulu3 SFT checkpoints, reasoning SFT on OpenThoughts3 raises the suite average of all three enriched reference mixtures, by \ptwoan{range.enriched.sft-ot3.change.avg.min} to \ptwoan{range.enriched.sft-ot3.change.avg.max} points with every interval above zero (Table~\ref{tab:phase2_endpoints}). For each pre-training dataset, front-loading adds \ptwoan{enrichment.difference.avg.min} to \ptwoan{enrichment.difference.avg.max} points to the gain, every interval above zero (Appendix~\ref{app:phase2-enrichment}). Front-loading instruction and reasoning data enables large gains from reasoning SFT across all three reference pre-training datasets. Under the same SFT recipe, their front-loaded models improve on the reasoning suite average, whereas their models pretrained without front-loading decline.

The original reference mixtures' declines coincide with very long outputs and frequent missing final answers: after reasoning SFT, \ptwoan{cutoff.matched.sft-ot3.but-gsm8k.min} to \ptwoan{cutoff.matched.sft-ot3.but-gsm8k.max}\% of their answers are near the generation limit on every task but GSM8K, against at most \ptwoan{cutoff.matched.sft.max}\% after SFT (Appendix Table~\ref{tab:phase2_cutoff}). In the audited OT3 sample, \povl{tokens.ot3.truncated}\% of training targets are cut at 16,384 tokens without a supervised end-of-turn token, which may contribute to this noncompletion. Under AceReason~\cite{liu2025acereason} and Nemotron-Cascade~\cite{wang2025nemotroncascade}, whose targets end in \povl{tokens.ar.ended}\% and \povl{tokens.nc.ended}\% of samples (Appendix Table~\ref{tab:phase2_tokens}), the original reference mixtures still gain at most \povl{t4.ref.ended.max} MATH500 points (Table~\ref{tab:heldout_reasoning}). Limited MATH500 improvement therefore also occurs with training data with substantially less truncation, and the contribution of truncation to the OT3-specific declines remains unisolated. These declines establish failure under the tested recipe without separating a deficit in mathematical competence from termination or answer-format failures.

\begin{table}[t]
\caption{\textbf{Reasoning post-training.} Every model undergoes SFT on the same 30K-sample OpenThoughts3 dataset. Benchmark columns and the suite average are the endpoint, and $\Delta$ is the change in the suite average from each row's starting checkpoint. Evaluation uses Protocol~B rather than Table~\ref{tab:phase1_zoo}'s Protocol~A. Scores are on the full benchmarks, which include items identified in the training data (Section~\ref{sec:methods-decontam}), so they are not uniformly held-out estimates. Starting scores, SDs and the external references are in Appendix Table~\ref{tab:phase2_endpoints_full}, and the interval method in Appendix~\ref{app:stats}.}
\label{tab:phase2_endpoints}
\centering
\footnotesize
\setlength{\tabcolsep}{2pt}
\begin{tabular*}{\linewidth}{@{\extracolsep{\fill}}l*{11}{c}@{\hspace{8pt}}cc@{}}
\toprule
 & \multicolumn{5}{c}{Mathematics} & \multicolumn{3}{c}{Code} & \multicolumn{2}{c}{Science/QA} & IF & \multicolumn{2}{c}{Suite average} \\
\cmidrule(lr){2-6}\cmidrule(lr){7-9}\cmidrule(lr){10-11}\cmidrule(lr){12-12}\cmidrule(l){13-14}
Model & A24 & A25 & AMC & M500 & GSM8K & HE & LCB & MBPP & GPQA & JEE & IFE & Avg & $\Delta$ [95\% CI] \\
\midrule
\multicolumn{14}{@{}l}{\textbf{(a) Main comparison: Tulu3 SFT $\rightarrow$ OT3-30K}} \\
\multicolumn{14}{@{}l}{\textit{Matched compute, 300B tokens}} \\
MixtureVitae & 11.1 & 16.7 & 46.7 & 71.0 & 49.0 & 51.0 & 11.5 & 28.5 & 28.8 & 18.8 & 42.1 & 34.1 & $+10.7$~{\scriptsize$[+8.2, +13.2]$} \\
Comma0.1 & 0.0 & 0.0 & 0.0 & 1.3 & 13.4 & 1.4 & 0.0 & 0.1 & 26.8 & 2.6 & 36.8 & 7.5 & $-4.0$~{\scriptsize$[-5.1, -3.0]$} \\
Nemotron-CC-HQ & 0.0 & 0.0 & 1.7 & 1.5 & 6.3 & 0.2 & 0.0 & 0.0 & 24.2 & 3.7 & 34.7 & 6.6 & $-1.3$~{\scriptsize$[-2.0, -0.6]$} \\
FineWeb-Edu & 0.0 & 0.0 & 1.7 & 0.6 & 6.2 & 0.0 & 0.0 & 0.0 & 23.9 & 1.9 & 33.4 & 6.2 & $-1.3$~{\scriptsize$[-2.3, -0.5]$} \\
\addlinespace
\multicolumn{14}{@{}l}{\textit{Enriched, 300B tokens}} \\
Comma0.1 & 15.6 & 23.3 & 50.8 & 74.7 & 49.5 & 62.2 & 13.6 & 30.1 & 27.9 & 25.8 & 44.3 & 38.0 & $+15.8$~{\scriptsize$[+13.2, +18.4]$} \\
Nemotron-CC-HQ & 16.7 & 12.2 & 46.7 & 72.1 & 48.2 & 57.7 & 12.7 & 28.6 & 31.3 & 23.0 & 39.4 & 35.3 & $+14.2$~{\scriptsize$[+11.6, +16.7]$} \\
FineWeb-Edu & 16.7 & 18.9 & 40.8 & 69.4 & 48.0 & 53.5 & 11.3 & 17.1 & 30.1 & 19.1 & 41.0 & 33.3 & $+13.3$~{\scriptsize$[+10.7, +16.0]$} \\
\midrule
\multicolumn{14}{@{}l}{\textbf{(b) MixtureVitae starting point controls}} \\
16K extended & 8.9 & 25.6 & 42.5 & 69.8 & 58.8 & 54.7 & 13.4 & 28.8 & 30.1 & 18.4 & 40.9 & 35.6 & $+7.6$~{\scriptsize$[+5.2, +10.0]$} \\
Tulu3 SFT + DPO & 0.0 & 4.4 & 17.5 & 34.4 & 44.4 & 46.1 & 8.6 & 34.5 & 27.1 & 11.5 & 49.2 & 25.3 & $+0.5$~{\scriptsize$[-1.5, +2.7]$} \\
\bottomrule
\end{tabular*}
\end{table}

\paragraph{Phase 2 recovers what Phase 1 erodes, and also works without Tulu3.}
The same reasoning SFT procedure also recovers the long-context mathematics performance that Tulu3 erodes in Section~\ref{sec:phase1}, so that erosion is not a limit of the base, although the recovery does not identify its cause. Applying OpenThoughts3 directly to MV's 16K extended checkpoint, with no Tulu3 stage, reaches \ptwo{mv.ot3.avg} on the suite average and \ptwo{mv.ot3.m500} on MATH500, close to the \ptwo{mv.sft-ot3.m500} of the main route through Tulu3 SFT, so for MV the SFT run works without Tulu3. The 16K extension itself trains on instruction data, so this route is not free of it.%

\paragraph{Reasoning SFT leaves MV's language understanding nearly unchanged.}
Measured on the same questions, with the identified overlap items excluded, the reasoning SFT on OpenThoughts3 changes its 11-task language average by \povl{lang.mv.sft-ot3} points from the SFT checkpoint, the main Phase~2 route (95\% interval \povl{lang.mv.sft-ot3.lo} to \povl{lang.mv.sft-ot3.hi}), and by \povl{lang.mv.sft-ot3.full} on all items (Appendix Tables~\ref{tab:language_changes} and~\ref{tab:overlap_results}).

\subsection{Sensitivity to pretraining composition and data for reasoning SFT}
\label{sec:receptivity}

Two controls test how sensitive MV's response to reasoning SFT is to its pretraining data and to the corpus used for reasoning SFT, without identifying a mechanism.

\paragraph{Excluding the OpenThoughts3 source from pretraining reduces the subsequent gain.}
Table~\ref{tab:ot3_pretrain_ablation} compares MV and OT3-excluded MV, both pretrained for 300B tokens, with the same reasoning SFT applied directly to their 16K extended checkpoints. Excluding OpenThoughts3 reduces the suite average gain by \ptwoan{exclusion.difference.avg} points \ptwoan{exclusion.difference.avg.ci} and the MATH500 gain by \ptwoan{exclusion.difference.m500} \ptwoan{exclusion.difference.m500.ci}. The mathematical gain remains positive without OT3, and the contrast persists after excluding identified benchmark overlaps. This ablation removes the OT3 source while most of its mathematical questions remain elsewhere in pretraining; it does not isolate question exposure, response content or repetition. Appendix~\ref{app:phase2-exclusion} gives the detailed estimates and reruns with a separate seed for each question.

\begin{table}[t]
\caption{\textbf{Effect of excluding the OpenThoughts3 (OT3) source from pretraining.} Two 1.7B models pretrained for 300B tokens, with and without the OT3 source, undergo SFT on the same 30K-sample OpenThoughts3 dataset directly from their 16K extended checkpoints, without Tulu3. Cells show the mean over three sampled evaluations, with SD below. Avg is the unweighted mean of all eleven benchmarks. Evaluation follows Protocol~B.}
\label{tab:ot3_pretrain_ablation}
\newcommand{\otstat}[2]{\shortstack[c]{#1\\[-0.5pt]{\footnotesize $\pm #2$}}}
\newcommand{\otstage}[1]{\shortstack[l]{#1\\[-0.5pt]{\footnotesize\strut}}}
\begingroup
\small
\setlength{\tabcolsep}{2pt}
\renewcommand{\arraystretch}{1.05}
\centering
\begin{tabular*}{\linewidth}{@{\extracolsep{\fill}}l*{12}{c}@{}}
\toprule
& \multicolumn{5}{c}{Mathematics} & \multicolumn{3}{c}{Code} & \multicolumn{2}{c}{Science/QA} &  &  \\
\cmidrule(lr){2-6}\cmidrule(lr){7-9}\cmidrule(lr){10-11}
Stage & \textbf{A24} & \textbf{A25} & \textbf{AMC} & \textbf{M500} & \textbf{GSM8K} & \textbf{HE} & \textbf{LCB} & \textbf{MBPP} & \textbf{GPQA} & \textbf{JEE} & \textbf{IFE} & \textbf{Avg} \\
\midrule
\multicolumn{13}{@{}l}{\textit{With OT3 source}} \\[2pt]
\otstage{Before} & \otstat{3.3}{3.33} & \otstat{8.9}{3.85} & \otstat{25.8}{12.58} & \otstat{46.5}{11.29} & \otstat{55.0}{1.78} & \otstat{43.7}{0.93} & \otstat{8.9}{0.27} & \otstat{31.3}{1.47} & \otstat{26.9}{0.29} & \otstat{10.7}{1.58} & \otstat{46.6}{0.30} & \otstat{28.0}{2.73} \\[3pt]
\otstage{After} & \otstat{8.9}{5.09} & \otstat{25.6}{1.92} & \otstat{42.5}{6.61} & \otstat{69.8}{1.25} & \otstat{58.8}{1.52} & \otstat{54.7}{3.36} & \otstat{13.4}{0.87} & \otstat{28.8}{1.91} & \otstat{30.1}{4.98} & \otstat{18.4}{0.41} & \otstat{40.9}{1.14} & \otstat{35.6}{1.15} \\[3pt]
\addlinespace[1pt]
\multicolumn{13}{@{}l}{\textit{Without OT3 source}} \\[2pt]
\otstage{Before} & \otstat{1.1}{1.92} & \otstat{0.0}{0.00} & \otstat{12.5}{4.33} & \otstat{29.8}{4.33} & \otstat{55.7}{0.57} & \otstat{36.4}{1.86} & \otstat{6.6}{2.60} & \otstat{32.3}{1.40} & \otstat{26.1}{0.77} & \otstat{11.0}{1.89} & \otstat{49.4}{0.46} & \otstat{23.7}{0.91} \\[3pt]
\otstage{After} & \otstat{2.2}{1.92} & \otstat{3.3}{0.00} & \otstat{14.2}{3.82} & \otstat{38.5}{1.10} & \otstat{58.5}{0.22} & \otstat{39.8}{3.92} & \otstat{5.0}{1.74} & \otstat{33.5}{1.33} & \otstat{27.9}{1.05} & \otstat{10.4}{1.42} & \otstat{46.1}{0.46} & \otstat{25.4}{0.50} \\[3pt]
\bottomrule
\end{tabular*}
\par
\endgroup

\vspace{3pt}
\noindent\begin{minipage}{\linewidth}\footnotesize
\textbf{Suite-average gain:} with the OT3 source, $+7.6$, without it, $+1.7$ points.
\end{minipage}
\end{table}

\paragraph{The gains are not confined to OpenThoughts3 only.}
We next substitute three alternative reasoning corpora for OpenThoughts3 (Table~\ref{tab:heldout_reasoning}). The runs match 30K examples, five epochs, and optimization settings, but supervised token exposure ranges from \povl{tokens.min} to \povl{tokens.max} (Appendix Table~\ref{tab:phase2_tokens}). Gains occur again broadly on math/code/reasoning evals. On the common \povl{math500.left}-problem MATH500 subset, MV gains \povl{t4.mv.ot3} points from its Tulu3 SFT checkpoint under OpenThoughts3, and \povl{t4.mv.ar}, \povl{t4.mv.nc} and \povl{t4.mv.sr} under AceReason, Nemotron-Cascade and Superior-Reasoning~\cite{yan2026dasd}, with every interval excluding zero. Large gains thus occur with all four reasoning corpora (Appendix Table~\ref{tab:heldout_mv_grid}), while \povl{corpus.alt.min} to \povl{corpus.alt.max}\% of the alternative corpora's sampled questions match MV's pretraining reasoning pool (Appendix Table~\ref{tab:corpus_overlap}). These experiments therefore test robustness across various reasoning datasets used in post-training, while not excluding amplification effects in post-training due to repetition of reasoning data already included in pre-training. The size and profile of the gain depend on the corpus and the starting checkpoint (Appendix Table~\ref{tab:heldout_mv_grid}).

\begin{table}[t]
\centering
\caption{\textbf{Large MATH500 gains for MixtureVitae across reasoning corpora, small changes for the original reference mixtures.} Change in MATH500 accuracy when each base's Tulu3 SFT checkpoint receives 30K samples from one of four reasoning corpora, on the common 287-problem subset left after excluding the identified overlaps (Section~\ref{sec:methods-decontam}). Brackets are 95\% paired bootstrap intervals. \textbf{Bold} and \emph{italic} mark significant increases and decreases after Benjamini--Hochberg correction over the 20 changes. Appendix Table~\ref{tab:heldout_reasoning_full} gives all 500 problems. Protocol~B (Appendix Table~\ref{tab:eval-settings-B}).}
\label{tab:heldout_reasoning}
\small
\setlength{\tabcolsep}{4pt}
\resizebox{\linewidth}{!}{%
\begin{tabular}{lrrrr}
\toprule
\textbf{Base} & \textbf{OpenThoughts3} & \textbf{AceReason} & \textbf{Nemotron-Cascade} & \textbf{Superior-Reasoning} \\
\midrule
MixtureVitae & $\bm{+41.9}$ {\scriptsize$[+37.6, +46.5]$} & $\bm{+38.7}$ {\scriptsize$[+34.3, +43.1]$} & $\bm{+38.4}$ {\scriptsize$[+34.0, +42.5]$} & $\bm{+26.6}$ {\scriptsize$[+22.5, +30.8]$} \\
\midrule
Comma0.1 & $-0.1$ {\scriptsize$[-1.4, +1.2]$} & $+0.5$ {\scriptsize$[-0.8, +1.7]$} & $+1.6$ {\scriptsize$[+0.3, +3.0]$} & $+0.5$ {\scriptsize$[-0.8, +1.7]$} \\
FineWeb-Edu & $+0.0$ {\scriptsize$[-0.9, +0.8]$} & $+1.0$ {\scriptsize$[+0.0, +2.2]$} & $+0.9$ {\scriptsize$[-0.1, +2.0]$} & $+1.3$ {\scriptsize$[+0.1, +2.6]$} \\
Nemotron-CC-HQ & $+0.5$ {\scriptsize$[-0.7, +1.5]$} & $+1.5$ {\scriptsize$[+0.0, +3.1]$} & $+0.9$ {\scriptsize$[-0.6, +2.3]$} & $+0.5$ {\scriptsize$[-0.7, +1.6]$} \\
SmolLM2 & $+0.3$ {\scriptsize$[-2.2, +2.8]$} & $\bm{+7.2}$ {\scriptsize$[+4.3, +10.2]$} & $\bm{+7.2}$ {\scriptsize$[+4.2, +10.1]$} & $\bm{+7.5}$ {\scriptsize$[+4.8, +10.2]$} \\
\bottomrule
\end{tabular}}
\end{table}

\paragraph{Drop on instruction following alongside reasoning gains.}
From the Tulu3 SFT checkpoint, the four reasoning corpora raise MV's mathematics average by \ptwoan{range.mv.from-sft.math.min} to \ptwoan{range.mv.from-sft.math.max} points and change its IFEval score by \ptwoan{range.mv.from-sft.if.max} to \ptwoan{range.mv.from-sft.if.min} (Appendix Table~\ref{tab:phase2_domain_changes}). IFEval falls significantly after \ptwoan{count.if-declines} of the \ptwoan{count.reasoning-runs} reasoning SFT runs in that table. IFEval decrease can have multiple causes: degree of specialization on reasoning, response style and answer termination change together after post-training. Running DPO first limits the loss under OpenThoughts3 to \ptwoan{mv.dpo-ot3.change.if}, but that SFT run also gains only \ptwoan{mv.dpo-ot3.change.math} in mathematics, and from DPO the other three corpora lower IFEval by \ptwoan{range.mv.from-dpo.others.if.max} to \ptwoan{range.mv.from-dpo.others.if.min}.

\section{Related work}
\label{sec:related_work}
\textbf{Permissively-licensed Pretraining Datasets.}
CommonCorpus~\cite{langlais2025commoncorpus} collects $\approx$ 2T tokens of uncopyrighted, permissively licensed data, and MixtureVitae~\cite{nguyen2026mixturevitae} showed that much of the gap to mixed-license datasets closes when a large share of reasoning and synthetic data enters pretraining.

\textbf{Highly Performant Pretraining Datasets.}
Quality filtering of web data is key to recent improvements in pretraining datasets. FineWeb-Edu~\cite{penedo2024fineweb} introduced a filter for high educational value, delivering substantial gains on benchmarks such as ARC~\cite{clark2018think} and MMLU~\cite{hendrycks2020measuring}. Nemotron-CC~\cite{su2025nemotroncctransformingcommoncrawl} combined classifier ensembles with synthetic rephrasing for a better balance of quality and size.
On the evaluation side, \texttt{open-sci-ref}~\cite{nezhurina2025opensciref} established a protocol for evaluating pretraining mixtures, finding Nemotron-CC-HQ~\cite{su2025nemotroncctransformingcommoncrawl} to be the strongest pretraining dataset, followed by DCLM~\cite{li2024datacomplm} and FineWeb-Edu, across multiple model sizes.

\textbf{Instruction and Reasoning Data in Pretraining.}
Prior work establishes that post-training outcomes depend on earlier training. LIMA~\cite{zhou2023lima} and LIMO~\cite{yelimo} demonstrate strong performance after limited supervised fine-tuning of existing models,
motivating the importance of previously acquired knowledge.
Front-Loading Reasoning~\cite{akter2025front} directly varies reasoning data during from-scratch pretraining and studies its interaction with
subsequent SFT and RL. PRISM~\cite{runwal2026prism} examines how
reasoning-rich mid-training affects retention and downstream RL, while Zhang et al.~\cite{zhang2026interplay} use controlled synthetic tasks to isolate how prior exposure and training difficulty shape post-training generalization. 
Our study extends these investigations to permissive-first sourcing. By including or excluding the same instruction and reasoning subset
across \pfl{n.substrates.word} pre-training datasets, we measure the benefit of reasoning enrichment within each pre-training dataset and compare post-trained models at matched front-loading.
Experiments that remove mixture components or vary the reasoning corpus test how pretraining composition affects the response to reasoning SFT.
The distinction is therefore the controlled pre-training dataset comparison and its implications for permissive-first pretraining, rather than
reasoning enrichment itself.

\textbf{Open Post-Training Datasets and Recipes.}
OpenThoughts~\cite{guha2025openthoughts} provides a scalable pipeline for generating questions paired with responses, reaching strong results on AIME24/25 and GPQA-D~\cite{rein2024gpqa}. Tulu-3~\cite{lambert2024tulu} is a complete post-training recipe with an SFT stage and preference tuning via DPO~\cite{rafailov2023direct}. DeepSeek-R1~\cite{guo2025deepseek}, DAPO~\cite{yu2025dapo} and s1~\cite{muennighoff2025s1} induce reasoning through RLVR or test-time scaling. These papers primarily vary the post-training algorithm or reasoning data. In contrast, we largely hold post-training fixed and ask how pretraining data composition changes a base model’s receptivity to the post-training procedure.

\section{Discussion and conclusion}
\label{sec:discussion}

Front-loading reasoning/instruct data into pretraining supports strong post-training also in the setting where permissive data is utilized. After Tulu3, MixtureVitae achieves more than twice the reasoning and instruction suite average of every original matched-compute reference. The factorial extends this result beyond MixtureVitae: adding the same instruction and reasoning subset improves math/code/reasoning evals following post-training across all four pre-training datasets, and with it both permissive mixtures are competitive at 4K and lead both non-permissive mixtures at 16K.

Pretraining composition also strongly determines receptivity to further reasoning post-training. MixtureVitae and the three reasoning/instruct enriched reference mixtures show large gains following the reasoning SFT on OpenThoughts3, while skipping front-loading shows a clear disadvantage for all mixtures. This contrast persists after excluding identified benchmark overlaps and is not specific to post-training on OpenThoughts3, persisting for three additional reasoning corpora. A separate ablation excluding the OpenThoughts3 source from pretraining strongly reduces MixtureVitae's gains under the same subsequent reasoning SFT procedure, showing that its advantage in reasoning post-training depends on front-loading reasoning data into pretraining.

Pretraining mixtures should therefore be compared by both their post-trained endpoints and their response to further training. Base model rankings can switch: at 4K, MixtureVitae is behind both enriched non-permissive references before post-training but becomes competitive thereafter. While catching up or even outperforming on math/code/reasoning, front-loaded permissive mixtures still show gaps on general language understanding. Further closing the language gap under permissive sourcing and preserving instruction following through reasoning training are subject of follow-up work. The findings are optimistic for the open foundation model community - if front-loading reasoning/instruct data, permissive pre-training data can also provide a strong base model for an effective post-training pipeline, offering a path towards capable open models where data, recipes, and checkpoints can be shared with a reduced or none legal risk~\footnote{This does not constitute legal advice, but provides outlook for the future of research based on permissive data.}.


\paragraph{Limitations.}
\label{sec:limitations}
Our main comparisons use 1.7B-parameter models pretrained on 300B tokens, scaling trends obtained from smaller scale experiments do not provide accurate predictions towars larger unseen scales. Intervals quantify evaluation uncertainty for fixed checkpoints and variability across training runs is unmeasured. We test Tulu3 SFT, DPO and reasoning SFT, while reinforcement learning and larger reasoning data scale budgets are left for follow-up work. Comparisons across reasoning corpora match sample counts and epochs, but differ in the number of tokens. The overlap audit covers only part of the pretraining data and does not establish which documents each run sampled. Parts of coding evals used in Phase 2 (LiveCodeBench and MBPP) are leaked in the pre-training data, which might exaggerate the absolute scores. Appendix~\ref{app:limitations} provides further details and discusses additional limitations, including truncated OpenThoughts3 training targets.\label{mainlastpage}

\begin{ack}
We acknowledge co-funding by EU from Digital Europe Programme under grant no. 101195233 (openEuroLLM) and  under grant no. 101198470 (LLMs4EU), funding by EU Horizon under grant no. 101214398 (ELLIOT), co-funding from EuroHPC Joint Undertaking programme under grant no. 101182737 (MINERVA), funding by the German Federal Ministry of Research, Technology and Space (BMFTR) under grant no. 01IS24085C (OPENHAFM) and under the grant 16HPC117K (MINERVA).

We gratefully acknowledge the Gauss Centre for Supercomputing e.V. for funding this work by providing computing time through the John von Neumann Institute for Computing (NIC) on the supercomputer JUWELS Booster at Jülich Supercomputing Centre (JSC), storage resources on JUST granted and operated by JSC and supported by Helmholtz Data Federation (HDF), computing time granted by the JARA and JSC on the supercomputer JURECA at JSC, through the JUREAP (JUPITER Early Access Program), and computing time provided through the Gauss AI Competition (reformo) on JUPITER via GCS and BMFTR.

LAION further acknowledges a public storage grant from  HuggingFace, enabling broad community access to open-source research outputs through HuggingFace repositories. We also thank the teams operating the supercomputing facilities at JSC for their support, especially Björn Hagemeier for assistance with data storage and handling.

We also would like to express gratitude to all the people who are working on making code, models and data publicly available, advancing community based research and making research more reproducible. Specifically, we would like to thank Open-$\Psi$ (Open-Sci) Collective\footnote{\url{https://discord.gg/GsKh4mBVcv}}, openEuroLLM Consortium\footnote{\url{https://openeurollm.eu}} and all the members of the LAION Discord server\footnote{\url{https://discord.gg/BZqhreFazY}} community for providing fruitful ground for scientific exchange and open-source development.
\end{ack}

\bibliographystyle{unsrt}
\bibliography{add_reference,references}


\clearpage
\begin{appendix}

\let\appxtable\table \let\endappxtable\endtable
\renewenvironment{table}[1][]{\appxtable[!htbp]}{\endappxtable}
\let\appxfigure\figure \let\endappxfigure\endfigure
\renewenvironment{figure}[1][]{\appxfigure[!htbp]}{\endappxfigure}
\renewcommand{\floatpagefraction}{0.75}
\renewcommand{\topfraction}{0.9}
\renewcommand{\textfraction}{0.08}
\setcounter{topnumber}{3}
\setcounter{totalnumber}{4}
\setlength{\floatsep}{10pt plus 2pt minus 2pt}
\setlength{\textfloatsep}{12pt plus 2pt minus 4pt}
\setlength{\intextsep}{10pt plus 2pt minus 2pt}

\begin{center}
{\Large\bf Appendix}
\end{center}

\section*{Appendix guide}
\phantomsection
\addcontentsline{toc}{section}{Appendix guide}
\label{app:guide}

Appendices~\ref{appendix:exp_details} and~\ref{app:eval} give the methods, including the
benchmark-overlap audit, Appendices~\ref{app:zoo} to~\ref{app:phase2} the complete results and
controls of the main experiments, and Appendix~\ref{app:auxiliary} the auxiliary experiments.

\begin{center}
\small
\begin{tabular}{@{}l l r@{}}
\hyperref[app:reproducibility]{} & \hyperref[app:reproducibility]{Reproducibility Statement} & \pageref{app:reproducibility} \\
\hyperref[appendix:exp_details]{\ref*{appendix:exp_details}} & \hyperref[appendix:exp_details]{Training data and implementation details} & \pageref{appendix:exp_details} \\
\hyperref[app:eval]{\ref*{app:eval}} & \hyperref[app:eval]{Evaluation and statistical methods} & \pageref{app:eval} \\
\hyperref[app:zoo]{\ref*{app:zoo}} & \hyperref[app:zoo]{Phase~1: complete results} & \pageref{app:zoo} \\
\hyperref[app:factorial]{\ref*{app:factorial}} & \hyperref[app:factorial]{Front-loading across pre-training datasets} & \pageref{app:factorial} \\
\hyperref[app:phase2]{\ref*{app:phase2}} & \hyperref[app:phase2]{Reasoning post-training: controls and diagnostics} & \pageref{app:phase2} \\
\hyperref[app:auxiliary]{\ref*{app:auxiliary}} & \hyperref[app:auxiliary]{Auxiliary experiments} & \pageref{app:auxiliary} \\
\hyperref[app:limitations]{\ref*{app:limitations}} & \hyperref[app:limitations]{Limitations and broader impact} & \pageref{app:limitations} \\
\hyperref[app:contributions]{\ref*{app:contributions}} & \hyperref[app:contributions]{Author contributions} & \pageref{app:contributions} \\
\end{tabular}
\end{center}

\section*{Reproducibility Statement}
\phantomsection
\addcontentsline{toc}{section}{Reproducibility Statement}
\label{app:reproducibility}

\paragraph{What is released.}
The code that writes every table, figure and result number of this paper from its evaluation
records is at
\href{https://github.com/MixtureVitae/permissive-post-train}{\texttt{MixtureVitae/permissive-post-train}}
(MIT license). Its README gives the commands that download the records, rebuild every
generated file and compare each one with the version printed here. The records, including the
per-question scores that the intervals resample, are the Hugging Face dataset
\href{https://huggingface.co/datasets/permissive-post-train/evaluation-records}{\texttt{permissive-post-train/evaluation-records}}
(CC BY 4.0). The checkpoints are in four Hugging Face collections, each listing its
checkpoints in the order of the table rows with a note that names the row:
\href{https://huggingface.co/collections/permissive-post-train/phase-1-tulu3-sft-and-dpo-6ae09e509d978ba45019c9b7}{Phase~1}
(Section~\ref{sec:phase1}),
\href{https://huggingface.co/collections/permissive-post-train/front-loading-study-6ae09e548118fef05444aaa3}{the front-loading study}
(Section~\ref{sec:factorial}),
\href{https://huggingface.co/collections/permissive-post-train/phase-2-reasoning-sft-6ae09e57585b9bba124ba194}{Phase~2}
(Sections~\ref{sec:phase2} and~\ref{sec:receptivity}) and
\href{https://huggingface.co/collections/permissive-post-train/mixture-ablation-decontamination-04b-and-masking-6ae09e5ba146f87e077ab3f7}{the auxiliary experiments}
(Appendix~\ref{app:auxiliary}).

\paragraph{What the release covers.}
\begin{description}
\item[Rebuilding the paper's results.] The code and the records rebuild every table, figure and
result number. The Phase~2 code tasks enter through their aggregate scores, because most Phase~2 records hold
no per-question verdicts for them (Appendix~\ref{app:stats}).
\item[Evaluating the checkpoints again.] Appendix~\ref{app:protocols} gives both protocols and
the language settings, and the evaluation code is public:
\href{https://github.com/Ali-Elganzory/evalchemy/tree/8b7042082ba757d8e49accf550e822ee7582d787}{\texttt{Ali-Elganzory/evalchemy}}
for reasoning and
\href{https://github.com/OpenEuroLLM/oellm-eval/tree/cd465d40fac99540f0cfaf8bc982f154f3bcc0ea}{\texttt{OpenEuroLLM/oellm-eval}}
for language. Every checkpoint is on Hugging Face.
\item[Training the models again.] Section~\ref{sec:methods} and
Appendix~\ref{appendix:exp_details} give the recipes and the configurations of pretraining, the
16K extension and reasoning post-training. The training code is public:
\href{https://github.com/ontocord/mixturevitae/tree/7cf320fd3ca73cffb8cd86ff8320ba8ee8dd132e/train}{\texttt{ontocord/mixturevitae}}
for pretraining,
\href{https://github.com/OpenEuroLLM/post-training/blob/5e61dc8611538e25ca6e4a1c7375b13c868d0708/configs/llamafactory/long-context.yaml}{\texttt{OpenEuroLLM/post-training}}
for the 16K extension,
\href{https://github.com/Ali-Elganzory/alignment-handbook/tree/7ef2629c8895445385a08aeaccbc78d358c50673/recipes}{\texttt{Ali-Elganzory/alignment-handbook}}
for the Tulu3 stages, with their run settings, and
\href{https://github.com/open-thoughts/open-thoughts/tree/e86cf2dbbe69ae178aec302be33a3454a7183457/open_thoughts_3}{\texttt{open-thoughts/open-thoughts}}
for reasoning post-training, whose 30K samples and configuration are in
\href{https://huggingface.co/datasets/marianna13/open-thoughts3-30k}{\texttt{marianna13/open-thoughts3-30k}}.
Appendix~\ref{app:subset} gives the share of each enriched run that the instruction and
reasoning subset takes.
\end{description}

\FloatBarrier

\section{Training data and implementation details}
\label{appendix:exp_details}

\subsection{Pretraining mixtures and the instruction and reasoning subset}
\label{app:subset}

Every base of the main comparisons is a 1.7B model pretrained on 300B tokens under the
\texttt{open-sci-ref} recipe (Section~\ref{sec:methods}), so the bases differ only in their
pretraining data. The subset that the front-loading study adds to or removes from a mixture is
the instruction and reasoning data of MixtureVitae, 175B tokens. In the files of the public
release
(\href{https://huggingface.co/datasets/ontocord/MixtureVitae-v1-decontaminated}{\texttt{ontocord/MixtureVitae-v1-decontaminated}}),
it holds mathematics
(\texttt{dart-math}, \texttt{math}, \texttt{math\_word\_problems}, \texttt{prism\_math},
\texttt{nemo\_science\_math}), code (\texttt{ling-coder-sft}, \texttt{ling-coder-dpo},
\texttt{ling-coder-syntheticqa}), reasoning traces (\texttt{glaiveai-reasoning},
\texttt{open\_thoughts}, \texttt{os-q2}, \texttt{ring-lite-sft}) and other instruction data
(\texttt{few-shot}, \texttt{formatted\_text}, \texttt{misc\_instruct}, \texttt{pyedu\_reasoning}).
Pretraining is a single stage with no curriculum: every example is sampled at random from the
whole mixture, so the subset is spread over the whole run. The 175B tokens are the size of the
subset, not the share of a 300B-token run that it takes. The enriched Comma0.1,
Nemotron-CC-HQ and FineWeb-Edu runs give it the same share, \psetup{fl.share.ref}\% of their
tokens (\psetup{fl.share.ref.tokens}B, \psetup{fl.share.ref.passes} passes over the subset), its
share of MixtureVitae as computed from the 175B tokens. MixtureVitae's own copy of these files is
larger, mainly in \texttt{formatted\_text}, and takes \psetup{fl.share.mv}\% of MixtureVitae.
MixtureVitae without the subset trains on a pool of \psetup{fl.noinstruct.pool}B tokens, so about
\psetup{fl.noinstruct.repeat}\% of its 300B tokens repeat earlier data.

\subsection{Model and training configurations}
\label{app:hyperparams}

Table~\ref{tab:opensciref_scales} gives the two model scales and
Table~\ref{tab:training_schedules} the pretraining schedules of the 100B and 300B runs.
Pretraining is a single stage. Embeddings are tied, and FLOPs follow the $6N$ rule with the
embeddings included in $N$, as \texttt{open-sci-ref}~\citep{nezhurina2025opensciref} computes
them. The learning rate rises linearly to its peak over the warmup steps and decays to zero over
the cooldown, the last 20\% of the steps.

\begin{table*}[htbp]
\centering
\caption{Architecture and scales of the \texttt{open-sci-ref}~\citep{nezhurina2025opensciref} models. We used tied embedding weights in all experiments.}
\label{tab:opensciref_scales}

\renewcommand{\arraystretch}{1.5}
\begin{tabular}{@{}l c c c c c c@{}}
\toprule
\textbf{\makecell[l]{Parameters (B) \\ (Non-Emb + Emb)}} &
\textbf{Layers} &
\textbf{Hidden} &
\textbf{Heads} &
\textbf{\makecell[l]{FFN \\ Hidden}} &
\textbf{Memory} &
\textbf{\makecell[l]{FLOPs}} \\
\midrule
$0.35 + 0.05 = 0.40$ & 22 & 1024 & 16 & 3840 & $2.88\,\mathrm{GB}$ & $2.4\times10^{9}$ \\
$1.61 + 0.10 = 1.71$ & 24 & 2048 & 32 & 8192 & $9.884\,\mathrm{GB}$ & $1.0\times10^{10}$ \\
\bottomrule
\end{tabular}
\end{table*}

\begin{table}[htbp]
\centering
\caption{The training schedules used in our experiments.}
\label{tab:training_schedules}
\renewcommand{\arraystretch}{1.5}
\begin{tabular}{@{}l c c c c c@{}}
\toprule
\textbf{Tokens} &
\textbf{\makecell[c]{Global Batch Size \\ (tokens)}} &
\textbf{Iterations} &
\textbf{\makecell[c]{Learning \\ Rate}} &
\textbf{Warmup} &
\textbf{\makecell[c]{Cooldown \\ (20\%)}} \\
\midrule
100B  & 4.12M & 23,842  & $4\times10^{-3}$ & 8,334  & 4,768  \\
300B  & 4.12M & 72,661  & $4\times10^{-3}$ & 25,000 & 14,532 \\
\bottomrule
\end{tabular}
\end{table}

\paragraph{Long context extension}\label{app:longctx}
To extend a base's context window from 4K to 16K tokens, we use YaRN~\cite{peng2023yarn}, which
applies frequency-dependent interpolation to rotary position embeddings, with a scaling factor
of 4.0, and fine-tune all model parameters for one epoch with a learning rate of
$2 \times 10^{-4}$ and cosine decay. The training mixture uses a 30/70 split between long context
and short context data. The long context portion combines SeaLong~\cite{li2024sealong} and
LongAlign~\cite{bai2024longalign}, which provide instruction-following examples requiring
reasoning over extended documents. The short context portion is SmolTalk~\cite{allal2025smollm2},
a conversational instruction dataset. The result is each base's 16K extended checkpoint.

\paragraph{Tulu3 SFT and DPO.}
Phase~1 applies the SFT and DPO stages of the Tulu3 recipe to every base, with the Tulu3 SFT
mixture and preference data as filtered before training (Appendix~\ref{app:decontam}). The
training code that the Reproducibility Statement links holds the recipes of both stages, and
Table~\ref{tab:ot30k_sft_hyperparams} gives their settings. They follow the Tulu3 recipe in
learning rate, schedule, batch size and epochs. Three of them matter for reading the results.
The 16K checkpoints are post-trained with the same maximum lengths as the 4K ones,
\psetup{post.sft.max-length} tokens for SFT and \psetup{post.dpo.max-length} for DPO, so their 16K
context comes from the long context extension alone. SFT computes the loss on the whole
conversation, prompt included, as TRL does for data in conversational format unless told otherwise,
while the reasoning SFT of Phase~2 masks the prompt. Appendix~\ref{sec:masking_analysis} compares
SFT with the loss on the response tokens only. DPO uses $\beta = \psetup{post.dpo.beta}$ with the
standard sigmoid loss, while the Tulu3 recipe pairs the same $\beta$ with length normalization.

\paragraph{Reasoning SFT.}
Table~\ref{tab:ot30k_sft_hyperparams} also gives the settings of every reasoning post-training
run, whose loss covers the response tokens only.
All runs share one recipe, whatever the reasoning dataset. Each trains on 30,000 samples drawn
uniformly at random from one release: OpenThoughts3 (its sample is released as
\href{https://huggingface.co/datasets/marianna13/open-thoughts3-30k}{\nolinkurl{marianna13/open-thoughts3-30k}}),
\href{https://huggingface.co/datasets/nvidia/AceReason-1.1-SFT}{AceReason-1.1-SFT}~\citep{liu2025acereason},
the first SFT stage of
\href{https://huggingface.co/datasets/nvidia/Nemotron-Cascade-SFT-Stage-1}{Nemotron-Cascade}~\citep{wang2025nemotroncascade}
and
\href{https://huggingface.co/datasets/Alibaba-Apsara/Superior-Reasoning-SFT-gpt-oss-120b}{Superior-Reasoning-SFT-gpt-oss-120b}~\citep{yan2026dasd},
the last three under CC BY 4.0. Multi-turn samples keep all their turns.
Table~\ref{tab:phase2_tokens} gives each sample's domains and training tokens: the runs match
examples and epochs, not supervised tokens. In
the OpenThoughts3 sample, \povl{tokens.ot3.truncated}\% of the training targets are cut at 16,384
tokens without a supervised end-of-turn token, and \povl{tokens.ot3.unfinished}\% of its answers as
released never close their reasoning, before any cut.

\begin{table}[t]
\centering
\caption{\textbf{The reasoning datasets: domains and training tokens.} The 30,000 samples of the MixtureVitae runs as trained. Math to Other count the samples of each domain, as the release labels them: Other is general questions for Nemotron-Cascade and instruction following for Superior-Reasoning. Tokens are counted in the tokenized data that LLaMA-Factory stored for the runs, in the tokenizer of the \texttt{open-sci-ref} models, after the chat template and the cut at 16,384 tokens. At 16,384 is the percent of samples cut at the limit, whose target ends without the end-of-turn token, and Ends the percent trained to stop. Supervised tokens count the answer tokens over the five epochs. The runs match examples and epochs, not supervised tokens. In the OpenThoughts3 sample as released, 62.7\% of the answers never close their reasoning, before any cut.}
\label{tab:phase2_tokens}
\footnotesize
\setlength{\tabcolsep}{4pt}
\begin{tabular}{lrrrrrrrr}
\toprule
 & \multicolumn{4}{c}{Samples} & Tokens & At 16,384 & Ends & Supervised \\
\cmidrule(lr){2-5}
Dataset & Math & Code & Science & Other & Per sample & (\%) & (\%) & Tokens \\
\midrule
OpenThoughts3 & 21{,}326 & 6{,}268 & 2{,}406 & -- & 14{,}861 & 62.4 & 37.6 & 2.20B \\
Superior-Reasoning & 10{,}386 & 7{,}742 & 5{,}659 & 6{,}213 & 9{,}763 & 38.8 & 61.3 & 1.42B \\
AceReason & 20{,}146 & 9{,}854 & -- & -- & 7{,}517 & 4.5 & 95.5 & 1.10B \\
Nemotron-Cascade & 14{,}650 & 7{,}205 & 1{,}652 & 6{,}493 & 6{,}044 & 3.2 & 96.8 & 0.88B \\
\bottomrule
\end{tabular}
\end{table}

\begin{table}[htbp]
\centering
\caption{Settings of the three post-training stages. Each reasoning SFT run trains on
30{,}000 samples of OT3, AceReason, Nemotron-Cascade or Superior-Reasoning, with the same
settings. The 16K checkpoints are post-trained with the same maximum lengths as the 4K ones, so
their 16K context comes from the long context extension alone. DPO uses the standard sigmoid
loss, without the length normalization of the Tulu3 recipe. The reasoning SFT also uses the Liger
kernel and groups samples by length, with FlashAttention-2 for the Llama and Qwen architectures
and SDPA for the \texttt{open-sci-ref} architecture. A dash marks a setting of DPO only. The
Tulu3 data are
\protect\nolinkurl{ali-elganzory/tulu-3-sft-mixture-decontaminated} for SFT and
\protect\nolinkurl{ali-elganzory/llama-3.1-tulu-3-8b-preference-mixture-decontaminated} for DPO.}
\label{tab:ot30k_sft_hyperparams}
\small
\setlength{\tabcolsep}{4pt}
\begin{tabular}{@{}llll@{}}
\toprule
Setting & Tulu3 SFT & Tulu3 DPO & Reasoning SFT \\
\midrule
Framework               & TRL 0.27.1 SFTTrainer & TRL DPOTrainer & LLaMA-Factory \\
Training data           & 936{,}509 conversations & 272{,}585 pairs & 30{,}000 samples \\
Fine-tuning             & Full & Full & Full, DeepSpeed ZeRO-3 \\
Maximum length          & 4{,}096 & 2{,}048 (prompt 512) & 16{,}384 \\
Packing                 & No & No & No \\
Batch per step          & 128 & 128 & 128 (1 $\times$ 4 $\times$ 32 H100) \\
Epochs (steps)          & 2 (14{,}634) & 1 (2{,}130) & 5 (1{,}175) \\
Learning rate           & $5 \times 10^{-6}$ & $5 \times 10^{-7}$ & $4 \times 10^{-5}$ \\
Schedule, warmup        & Linear, 3\% & Linear, 10\% & Cosine, 10\% \\
Loss                    & Prompt and response tokens & Sigmoid DPO, $\beta = 5$ & Response tokens \\
Length normalization    & -- & No & -- \\
Optimizer               & AdamW & AdamW & Fused AdamW \\
Weight decay, clipping  & 0, 1.0 & 0, 1.0 & 0, 1.0 \\
Precision, seed         & BF16, 42 & BF16, 42 & BF16, 42 \\
\bottomrule
\end{tabular}
\end{table}

\FloatBarrier

\subsection{Benchmark overlap: filtering, audit and robustness}
\label{app:decontam}

\paragraph{Filtering before training.}
Table~\ref{tab:overlap_coverage} gives how each training dataset was filtered for benchmark
overlap before training. The Tulu3 SFT and preference data were processed with the default
configuration of corpus-assay~\cite{May_corpus-assay_benchmark_contamination_2026}, and the context extension data were used without
benchmark-overlap filtering. The historical index did not cover all evaluated benchmarks and
splits. Dataset and checkpoint names that contain ``decontaminated'' are the artifacts'
historical names, not a guarantee of benchmark disjointness.

\begin{table}[t]
\centering
\caption{\textbf{Benchmark-overlap filtering before training, and the audit.} How each training dataset was filtered for benchmark overlap before training, and what the audit read. ``Not audited'' means that no item-level match was looked for.}
\label{tab:overlap_coverage}
\footnotesize
\setlength{\tabcolsep}{4pt}
\begin{tabular}{p{0.38\linewidth}p{0.3\linewidth}l}
\toprule
Training data & Filtered before training & Audited \\
\midrule
16K extension data & None & Every message \\
Tulu3 SFT mixture, as trained & corpus-assay, default configuration & Every message \\
Tulu3 preference data, as trained & The same filter, probably on the prompts only & Prompt and both answers \\
Phase 2 30K samples of the four reasoning corpora & Not recorded & As trained, after the 16K cut \\
OpenThoughts3 source of MixtureVitae & Not recorded & Its 65,089 questions \\
MixtureVitae's other reasoning data (37 shards) & Filtered, index not established & Every document \\
Rest of MixtureVitae pretraining (web and other text) & Filtered, index not established & Not audited \\
Reference pretraining datasets and external models & As released & Not audited \\
\bottomrule
\end{tabular}
\end{table}

\paragraph{The audit.}
A retrospective audit looks for the evaluated benchmark items, on the splits and items the
evaluations score, in the training data that can be read (Table~\ref{tab:overlap_coverage}). It
combines 13-gram scans, using the default configuration of corpus-assay~\cite{May_corpus-assay_benchmark_contamination_2026}, with an exact
pass that matches each question verbatim after normalizing case, Unicode form and white space,
and counts the choices shown near it. An item counts as identified when a training document holds
at least half of its 13-grams, holds its question verbatim with its choices, or holds a
multiple-choice question of 60 characters or more without all its choices. These rules were fixed
before any model's answers were examined. Table~\ref{tab:overlap_items} gives the
\povl{items.found} items identified, of \povl{benchmarks.found} benchmarks. The audit does not
establish disjointness: it misses paraphrases and translations, short items without a 13-gram
can only be matched verbatim, the rest of MixtureVitae's pretraining data was not audited, and
whether a 300B-token run drew a given document of the pool is not recorded.

\begin{table}[t]
\centering
\caption{\textbf{Benchmark items identified in the training data.} Items is the number scored, Found the items identified anywhere, and Left those kept in the comparisons without them. The last six columns count the items found in each training dataset: the 16K extension data, the Tulu3 SFT and preference data as trained, the Phase 2 30K samples as trained, the OpenThoughts3 questions and the public samples of the three other reasoning corpora, and MixtureVitae's pretraining reasoning pool other than OpenThoughts3. An item can be found in several. No item of AIME25, HumanEval, GPQA-Diamond, IFEval or LAMBADA was identified, which means no item-level match under this procedure, not absence.}
\label{tab:overlap_items}
\scriptsize
\setlength{\tabcolsep}{4pt}
\begin{tabular}{lrrrrrrrrr}
\toprule
Benchmark & Items & Found & Left & 16K ext. & Tulu3 SFT & Tulu3 DPO & Phase 2 30K & Reasoning questions & MV pool \\
\midrule
CommonsenseQA & 1{,}221 & 670 & 551 & 15 & 650 & 204 & 12 & 4 & 0 \\
MATH500 & 500 & 213 & 287 & 2 & 1 & 0 & 7 & 1 & 211 \\
LiveCodeBench & 369 & 199 & 170 & 0 & 0 & 0 & 0 & 0 & 199 \\
JEEBench & 515 & 172 & 343 & 0 & 0 & 0 & 3 & 1 & 169 \\
OpenBookQA & 500 & 162 & 338 & 0 & 0 & 0 & 0 & 0 & 162 \\
MMLU & 14{,}042 & 79 & 13{,}963 & 9 & 13 & 3 & 13 & 0 & 62 \\
COPA & 100 & 45 & 55 & 0 & 2 & 7 & 0 & 0 & 39 \\
ARC-Easy & 2{,}376 & 36 & 2{,}340 & 1 & 23 & 11 & 0 & 0 & 3 \\
AMC23 & 40 & 26 & 14 & 0 & 0 & 0 & 2 & 1 & 26 \\
AIME24 & 30 & 25 & 5 & 0 & 0 & 0 & 0 & 0 & 25 \\
BoolQ & 3{,}270 & 21 & 3{,}249 & 0 & 15 & 3 & 0 & 4 & 0 \\
MBPP & 500 & 18 & 482 & 0 & 1 & 0 & 3 & 1 & 15 \\
WinoGrande & 1{,}267 & 17 & 1{,}250 & 0 & 14 & 6 & 0 & 0 & 0 \\
PIQA & 1{,}838 & 14 & 1{,}824 & 0 & 4 & 3 & 0 & 0 & 10 \\
ARC-Challenge & 1{,}172 & 12 & 1{,}160 & 0 & 8 & 3 & 0 & 0 & 1 \\
HellaSwag & 10{,}042 & 10 & 10{,}032 & 0 & 8 & 1 & 0 & 0 & 1 \\
GSM8K & 1{,}319 & 1 & 1{,}318 & 0 & 0 & 0 & 0 & 0 & 1 \\
\midrule
All & & 1{,}720 & &  &  &  &  &  &  \\
\bottomrule
\end{tabular}
\end{table}

\paragraph{Comparisons without the identified items.}
Every comparison of Phase 2, of Table~\ref{tab:heldout_reasoning}, of the front-loading study
and of the language suite is recomputed with the identified items left out of every compared
checkpoint, one common set for all, with the intervals, seeds and corrections of the full
benchmarks, whose published values the recomputation reproduces.
Table~\ref{tab:overlap_results} gives the principal comparisons, Table~\ref{tab:overlap_summary}
every family, and Table~\ref{tab:overlap_calls} the comparisons whose significance changes. The
principal MATH500 gains from reasoning SFT persist. Some calls of the front-loading study and of the
language suite change, mostly because leaving out many of a benchmark's items widens the
intervals. The Phase 2 suite averages keep the \povl{livecodebenchv5.found} LiveCodeBench and
\povl{mbpp.found} MBPP items identified, because the Phase 2 records hold no per-question verdicts
for the code tasks. This is a sensitivity analysis to excluding the identified items, not an
evaluation on uncontaminated items. The audit's code is in the released repository, and its item
identifiers and all \povl{comparisons.n} comparisons are released with the evaluation records.

\begin{table}[t]
\centering
\caption{\textbf{The principal comparisons with and without the identified items.} Changes in points with 95\% intervals, each from its own analysis (Sections~\ref{sec:phase2} and~\ref{sec:receptivity}), the MATH500 change from Table~\ref{tab:heldout_reasoning}'s. Without the items, MATH500 keeps 287 of its 500 problems, and every compared checkpoint is scored on the same items. The suite averages keep the LiveCodeBench and MBPP items found, because the Phase 2 records hold no per-question verdicts for the code tasks.}
\label{tab:overlap_results}
\footnotesize
\setlength{\tabcolsep}{4pt}
\begin{tabular}{lll}
\toprule
Comparison & All items & Without the identified items \\
\midrule
MV SFT$\to$OT3-30K, MATH500 & $+41.8$ {\scriptsize$[+38.5, +45.1]$} & $+41.9$ {\scriptsize$[+37.6, +46.5]$} \\
MV SFT$\to$OT3-30K, suite average & $+10.7$ {\scriptsize$[+8.2, +13.2]$} & $+11.0$ {\scriptsize$[+8.1, +13.9]$} \\
OT3-source exclusion, difference of MATH500 gains & $+14.5$ {\scriptsize$[+10.9, +18.4]$} & $+11.5$ {\scriptsize$[+6.3, +16.8]$} \\
OT3-source exclusion, difference of suite average gains & $+5.9$ {\scriptsize$[+2.2, +9.9]$} & $+7.8$ {\scriptsize$[+3.5, +12.1]$} \\
MV SFT$\to$OT3-30K, language average & $+0.23$ {\scriptsize$[-0.23, +0.66]$} & $+0.20$ {\scriptsize$[-0.21, +0.68]$} \\
\bottomrule
\end{tabular}
\end{table}

\begin{table}[t]
\centering
\caption{\textbf{Every comparison of the overlap analysis without the identified items.} For each family of comparisons: the number of comparisons, the largest change of an estimate in points, and how many cross the significance threshold ($q < 0.05$) in either direction. Leaving out many of a benchmark's items widens its intervals, so a call can change with little change in the estimate. Table~\ref{tab:overlap_calls} lists the calls that change, and the released audit has every comparison.}
\label{tab:overlap_summary}
\footnotesize
\setlength{\tabcolsep}{4pt}
\begin{tabular}{lrrr}
\toprule
Comparisons & $n$ & Largest change & Calls changed \\
\midrule
Table~\ref{tab:phase2_change_intervals}, changes of the suite average & 11 & 1.39 & 0 \\
Table~\ref{tab:phase2_change_intervals}, MATH500 changes & 11 & 2.29 & 1 \\
OT3-source exclusion, gains and their difference & 6 & 3.04 & 0 \\
Table 4, MATH500 changes & 20 & 1.93 & 1 \\
Factorial, front-loading effects & 24 & 1.84 & 0 \\
Factorial, pre-training dataset contrasts & 24 & 1.61 & 5 \\
Factorial, interactions & 12 & 1.02 & 1 \\
Language, changes of the average & 33 & 0.45 & 8 \\
Language, front-loading contrasts of the average & 20 & 0.46 & 1 \\
Language, changes of single tasks & 330 & 5.64 & 7 \\
Language, front-loading contrasts of single tasks & 200 & 5.82 & 11 \\
\bottomrule
\end{tabular}
\end{table}

\begin{table}[t]
\centering
\caption{\textbf{Comparisons whose significance changes without the identified items.} Estimates in points with 95\% intervals and Benjamini--Hochberg $q$-values, on all items and without the identified ones, for the families of Table~\ref{tab:overlap_summary} other than single language tasks.}
\label{tab:overlap_calls}
\scriptsize
\setlength{\tabcolsep}{4pt}
\begin{tabular}{lllll}
\toprule
 & \multicolumn{2}{c}{All items} & \multicolumn{2}{c}{Without them} \\
\cmidrule(lr){2-3}\cmidrule(lr){4-5}
Comparison & Estimate & $q$ & Estimate & $q$ \\
\midrule
MV DPO$\to$OT3-30K, MATH500 & $+4.3$ {\scriptsize$[+1.3, +7.2]$} & 0.008 & $+2.0$ {\scriptsize$[-1.7, +5.9]$} & 0.464 \\
FineWeb-Edu SFT$\to$AceReason, MATH500 & $+1.1$ {\scriptsize$[+0.3, +1.9]$} & 0.006 & $+1.0$ {\scriptsize$[+0.0, +2.2]$} & 0.105 \\
Pre-training datasets, MV $-$ Nemotron-CC-HQ, 4K, SFT & $+0.8$ {\scriptsize$[-0.9, +2.5]$} & 0.406 & $+2.4$ {\scriptsize$[+0.2, +4.6]$} & 0.035 \\
Pre-training datasets, MV $-$ FineWeb-Edu, 4K, SFT & $+0.7$ {\scriptsize$[-0.9, +2.3]$} & 0.407 & $+2.3$ {\scriptsize$[+0.4, +4.2]$} & 0.025 \\
Pre-training datasets, MV $-$ FineWeb-Edu, 4K, DPO & $+1.3$ {\scriptsize$[-0.5, +3.2]$} & 0.223 & $+2.8$ {\scriptsize$[+0.7, +5.2]$} & 0.015 \\
Pre-training datasets, MV $-$ Nemotron-CC-HQ, 16K, 16K base & $+2.6$ {\scriptsize$[+0.8, +4.3]$} & 0.006 & $+2.2$ {\scriptsize$[-0.1, +4.5]$} & 0.076 \\
Pre-training datasets, MV $-$ FineWeb-Edu, 16K, 16K base & $+3.0$ {\scriptsize$[+1.1, +4.9]$} & 0.007 & $+3.1$ {\scriptsize$[+0.0, +6.4]$} & 0.061 \\
Interaction, MV $-$ non-permissive, 4K, SFT & $-2.7$ {\scriptsize$[-4.5, -1.0]$} & 0.009 & $-1.8$ {\scriptsize$[-4.4, +0.6]$} & 0.520 \\
MV 16K base, from 4K base, language & $-0.87$ {\scriptsize$[-1.56, -0.15]$} & 0.042 & $-0.80$ {\scriptsize$[-1.71, +0.19]$} & 0.140 \\
MV OT3-30K, from 16K base, language & $+0.68$ {\scriptsize$[+0.30, +1.10]$} & 0.004 & $+0.75$ {\scriptsize$[+0.18, +1.34]$} & 0.059 \\
MV SFT$\to$OT3-30K, from 16K base, language & $+0.72$ {\scriptsize$[+0.12, +1.35]$} & 0.042 & $+0.86$ {\scriptsize$[+0.04, +1.63]$} & 0.109 \\
MV DPO$\to$OT3-30K, from 16K base, language & $+0.78$ {\scriptsize$[+0.19, +1.41]$} & 0.042 & $+0.86$ {\scriptsize$[+0.05, +1.63]$} & 0.109 \\
Comma0.1 SFT, from 16K base, language & $-0.95$ {\scriptsize$[-1.58, -0.29]$} & 0.005 & $-0.85$ {\scriptsize$[-1.70, +0.04]$} & 0.081 \\
Comma0.1 DPO, from 16K base, language & $-0.75$ {\scriptsize$[-1.37, -0.13]$} & 0.018 & $-0.73$ {\scriptsize$[-1.60, +0.15]$} & 0.116 \\
FineWeb-Edu 4K DPO, from 4K SFT, language & $+0.09$ {\scriptsize$[+0.03, +0.15]$} & 0.012 & $+0.10$ {\scriptsize$[+0.02, +0.19]$} & 0.060 \\
Nemotron-CC-HQ DPO, from SFT, language & $+0.17$ {\scriptsize$[+0.04, +0.30]$} & 0.068 & $+0.28$ {\scriptsize$[+0.13, +0.44]$} & 0.020 \\
Interaction, MV $-$ non-permissive, 16K base, language & $+1.22$ {\scriptsize$[+0.15, +2.33]$} & 0.028 & $+0.76$ {\scriptsize$[-0.78, +2.27]$} & 0.299 \\
\bottomrule
\end{tabular}
\end{table}

\paragraph{Memorization probes.}
Probes of the CommonsenseQA items found in the Tulu3 SFT data, in their training format, find no
reproduction of the choices of a training question, a small lift of the choices' likelihood only
inside the exact training text, and no consistent accuracy advantage over questions not found in
the training data, with
wide intervals. They are secondary diagnostics: they do not restore held-out status to questions
present in training.

\subsection{Compute}
\label{app:compute}

Table~\ref{tab:ot30k_sft_gpu_hours} gives the GPU-hours of each reasoning post-training run,
by model family and starting checkpoint, and each family's pretraining tokens. Each 16K
extension, of MixtureVitae, Comma0.1, DCLM, FineWeb-Edu and Nemotron-CC-HQ, took
\psetup{gpu.longctx.each} GPU-hours on \psetup{gpu.longctx.gpus} GH200 GPUs
(\psetup{gpu.longctx.nodes} nodes of \psetup{gpu.longctx.gpus-per-node}), for one epoch at about
16K tokens per sequence, with YaRN scaling and SDPA attention.

\begin{table}[htbp]
\centering
\caption{Compute of one OT3-30K SFT run, in GPU-hours on 32~H100 (8 nodes $\times$ 4 GPUs), by the checkpoint it starts from: the 16K extended checkpoint (the released base for Qwen), the Tulu3 SFT or the Tulu3 DPO checkpoint. A dash marks a run that does not exist. FA2 (Llama and Qwen) runs about twice as fast as SDPA (the \texttt{open-sci-ref} architecture). The OT3-30K run from SmolLM2's released Instruct model took 48 GPU-hours, and the 18 runs 1,417 together, not the compute of the whole project. The last two columns give each family's pretraining tokens and their ratio to MV's.}
\label{tab:ot30k_sft_gpu_hours}
\label{tab:budget}
\small
\begin{tabular}{@{}llrrrrr@{}}
\toprule
 & & \multicolumn{3}{c}{\textbf{OT3-30K SFT from}} & \multicolumn{2}{c}{\textbf{Pretraining}} \\
\cmidrule(lr){3-5}\cmidrule(l){6-7}
\textbf{Model family} & \textbf{Attention} & \textbf{Base} & \textbf{SFT} & \textbf{DPO} & \textbf{Tokens (T)} & \textbf{Ratio} \\
\midrule
MixtureVitae-1.7B    & SDPA & 106 & 106 & 105 & 0.3 & 1.0 \\
Comma0.1-1.7B        & SDPA & -- & 105 & 158 & 0.3 & 1.0 \\
FineWeb-Edu-1.7B     & SDPA & -- & 106 & -- & 0.3 & 1.0 \\
Nemotron-CC-HQ-1.7B  & SDPA & -- & 106 & 106 & 0.3 & 1.0 \\
\addlinespace
Qwen3-1.7B           & FA2  & 60 & 57 & 57 & 36 & 120.0 \\
Qwen2.5-1.5B         & FA2  & 53 & 53 & 52 & 18 & 60.0 \\
SmolLM2-1.7B         & FA2  & 48 & 44 & 47 & 11 & 36.7 \\
\bottomrule
\end{tabular}
\end{table}

\FloatBarrier

\section{Evaluation and statistical methods}
\label{app:eval}

\subsection{Evaluation protocols}
\label{app:protocols}

Two evaluation protocols are used (Table~\ref{tab:eval-settings-A}), and no value produced
under one is ever compared against a value produced under the other. Protocol~A decodes
greedily on every benchmark under one fixed generation budget, which is what makes thirteen
model families and three decoding seeds comparable, and it covers Phase 1, the 300B factorial,
and the mixture ablations. Protocol~B samples at temperature \psetup{proto-b.temperature}, with
three runs per checkpoint, and it covers every OpenThoughts3 experiment. Its generation limit
is longer on the short tasks, GSM8K, HumanEval, MBPP and IFEval, because models that have
received reasoning post-training emit long chains of thought that a short budget truncates.
Under Protocol~B, IFEval checks the whole response, reasoning trace included.
Both run \psetup{proto-b.lcb.task} on the same problems, and they differ in one task setting,
MBPP's shots. The same checkpoint therefore scores differently under the two, which is why every
result in Sections~\ref{sec:phase2} and~\ref{sec:receptivity} is reported as a paired change
against a starting checkpoint re-evaluated under Protocol~B. Chat benchmarks are run through
Evalchemy, an open evaluation framework for post-trained models, in the version that the
Reproducibility Statement links, and GSM8K through the LM Evaluation Harness \texttt{gsm8k}
task. The language suite (Table~\ref{tab:eval_settings_general})
is scored by the LM Evaluation Harness under its own settings, on neither reasoning protocol,
as accuracy in percent, normalized where the harness reports it.

\begin{table}[htbp]
\centering
\caption{%
\textbf{The two reasoning evaluation protocols.} Protocol~A, used for Phase~1, the front-loading study and the mixture ablations, decodes greedily, and its results are the mean and sample SD over decoding seeds 42, 1234 and 2025. Protocol~B, used for every OpenThoughts3-30K experiment, samples at temperature 0.7, with one answer per question in each of three runs, and its results are the mean and SD over the runs. A task has the same metric under both. GSM8K is scored by exact match on the last number of the answer, the LM Evaluation Harness's flexible-extract filter. The token limits are upper bounds, lower for a model with a shorter context. The suite average is the unweighted mean of the eleven tasks, which weights each domain by its number of tasks: mathematics at 45\%, code at 27\%, science at 18\% and instruction following at 9\%.%
}
\label{tab:eval-settings-A}
\label{tab:eval-settings-B}
\small
\setlength{\tabcolsep}{4pt}
\begin{tabularx}{\linewidth}{@{}l >{\raggedright\arraybackslash}X c r r@{}}
\toprule
 & & & \multicolumn{2}{c}{\textbf{Max.\ new tokens}} \\ \cmidrule(l){4-5}
\textbf{Task} & \textbf{Metric} & \textbf{Shots A / B} & \textbf{A} & \textbf{B} \\
\midrule
\multicolumn{5}{@{}l}{\emph{Mathematics}} \\
AIME24 (A24)~\citep{aime2024} & Accuracy & 0 / 0 & 32,768 & 32,000 \\
AIME25 (A25)~\citep{aime2025} & Accuracy & 0 / 0 & 32,768 & 32,000 \\
AMC23 (AMC)~\citep{maa2023amc} & Accuracy & 0 / 0 & 32,768 & 32,000 \\
MATH500 (M500)~\citep{hendrycks2021math} & Accuracy & 0 / 0 & 32,768 & 32,000 \\
GSM8K (GSM8K)~\citep{cobbe2021training} & Exact match (flexible extract) & 5 / 5 & 2,048 & 16,000 \\
\addlinespace[0.2em]
\multicolumn{5}{@{}l}{\emph{Code}} \\
HumanEval (HE)~\citep{chen2021evaluating} & Pass@1 (\texttt{python\_pass@1}) & 0 / 0 & 2,048 & 16,000 \\
LiveCodeBench (v5) (LCB)~\citep{jain2024livecodebench} & Pass@1 & 0 / 0 & 32,768 & 16,000 \\
MBPP (MBPP)~\citep{austin2021program} & Functional Pass@1 & 3 / 0 & 2,048 & 16,000 \\
\addlinespace[0.2em]
\multicolumn{5}{@{}l}{\emph{Science}} \\
GPQA-Diamond (GPQA)~\citep{rein2024gpqa} & Accuracy & 0 / 0 & 32,768 & 32,000 \\
JEEBench (JEE)~\citep{arora2023have} & Accuracy (JEE score) & 0 / 0 & 32,768 & 32,000 \\
\addlinespace[0.2em]
\multicolumn{5}{@{}l}{\emph{Instruction following}} \\
IFEval (IFE)~\citep{zhou2023instruction} & Instruction-level accuracy (strict) & 0 / 0 & 2,048 & 16,000 \\
\bottomrule
\end{tabularx}
\end{table}

\begin{table}[htbp]
\centering
\caption{%
Standard language understanding evaluation benchmarks used in our result tables.
All tasks use the standard LM Evaluation Harness~\citep{eval-harness} task definitions,
with the shot counts listed below, seed for selecting prompt examples 1234 and no chat template. Normalized
accuracy is the harness's \texttt{acc\_norm}, which scores each answer by its log-likelihood
divided by its length in characters. MMLU is the
harness's overall score, the mean over all 14{,}042 questions of its 57 subjects.%
}
\label{tab:eval_settings_general}
\scriptsize
\setlength{\tabcolsep}{3pt}
\begin{tabular}{@{}l l l l c@{}}
\toprule
\textbf{Abbr.} & \textbf{Task} & \textbf{Ref.} & \textbf{Metric} & \textbf{\#Shots} \\
\midrule
MMLU    & MMLU          & \citep{hendrycks2020measuring} & Accuracy & 5 \\
HellaS  & HellaSwag     & \citep{zellers2019hellaswag} & Normalized accuracy & 10 \\
CSQA    & CommonSenseQA & \citep{talmor2019commonsenseqa} & Accuracy & 10 \\
ARC-C   & ARC-Challenge & \citep{clark2018think} & Normalized accuracy & 10 \\
ARC-E   & ARC-Easy      & \citep{clark2018think} & Normalized accuracy & 10 \\
PIQA    & PIQA          & \citep{bisk2020piqa} & Normalized accuracy & 10 \\
BoolQ   & BoolQ         & \citep{clark2019boolq} & Accuracy & 10 \\
WinoG   & Winogrande    & \citep{sakaguchi2020winogrande} & Accuracy & 0 \\
OBQA    & OpenBookQA    & \citep{mihaylov2018openbookqa} & Normalized accuracy & 0 \\
COPA    & COPA          & \citep{copa} & Accuracy & 0 \\
LAMBADA & LAMBADA       & \citep{paperno2016lambada} & Accuracy & 0 \\
\bottomrule
\end{tabular}
\end{table}

\subsection{Statistical methodology and uncertainty}
\label{app:stats}

A result can vary for three reasons: evaluating the same checkpoint again, the finite number
of questions in each benchmark, and training the same recipe again. The standard deviations
of the results tables measure the first, the intervals the second, and no result of this
paper measures the third.

\paragraph{Repeated evaluation of one checkpoint.}
Every Protocol~A result is a mean over decoding seeds 42, 1234, and 2025, with the sample
standard deviation over the three. Greedy decoding leaves only the batching and kernel
nondeterminism of the inference engine, so these standard deviations are small, except on the
30-problem contest sets, where one problem is worth 3.3 points. Every Protocol~B result is a
mean over three runs sampled at temperature \psetup{proto-b.temperature}, so its standard
deviation measures how much the sampled answers vary. On most tasks every question of a run is
sampled with that run's seed, so the answers of one run are correlated, and the standard
deviation includes shifts shared by a whole run, which the intervals below, resampling questions,
do not cover (Appendix~\ref{app:phase2-exclusion}). For the language suite, the seeds change
only the few-shot examples of the prompt.

\paragraph{The finite number of questions.}
Intervals are pointwise 95\% percentile intervals from a paired item-level bootstrap with 2{,}000
replicates (20{,}000 for Tables~\ref{tab:stat-summary} and~\ref{tab:stat-summary-ablation}).
Each item is first scored as its mean over the seeds or runs. Each replicate resamples items
with replacement within each benchmark, which keeps the composition of the eleven-task average,
and recomputes the contrast on the resampled items. IFEval is scored by instruction, and the
instructions of one prompt share one response, so its replicates resample the prompts, keep
all instructions of each drawn prompt, and recompute the share of instructions followed. Every checkpoint in a contrast answers the
same items, so the interval is for the contrast itself. JEEBench awards partial credit, so
its item scores lie in $[0,1]$. Two-sided $p$-values come from the bootstrap distribution and
are adjusted with the Benjamini--Hochberg procedure within each family that a caption names.
The intervals themselves are not adjusted.
The language changes resample the questions of each language task in the same way.

\paragraph{The code tasks.}
The Protocol~A records hold a verdict for every code problem, so the Phase~1 and enrichment
intervals resample code problems like any other item. Most Phase~2 records hold no per-question
verdicts for HumanEval, LiveCodeBench and MBPP, so in every Phase~2 interval each of these
tasks adds its observed contrast
plus a normal term whose standard deviation is $\sum_k |w_k| \sqrt{p_k(1-p_k)/n}$ over the
checkpoints $k$ in the contrast, with $p_k$ the checkpoint's score, $n$ the number of problems
and $w_k$ the checkpoint's weight: $+1$ and $-1$ for a change, and $+1$, $-1$, $-1$ and $+1$ for
a difference between gains (each model's endpoint, then its start). This is the largest standard
deviation that resampling the problems could give the contrast, whatever the correlation between
the checkpoints, so these intervals are conservative for the code tasks, up to the normal
approximation.

\paragraph{Differences between training runs.}
Every comparison in this paper is between single trained checkpoints, so no standard
deviation or interval includes the variation between independent training runs of one
recipe. Estimating it would require repeating the 300B-token pretraining runs. A significant
difference therefore shows that two checkpoints differ on these benchmarks, not that every
training run of the two recipes would.

\paragraph{Reporting conventions.}
Scores are reported as mean$\pm$SD over repeated evaluations. A change is a checkpoint minus
the checkpoint it was trained from. One arrow ($\to$SFT) is one training stage, and a chain of
arrows ($\to$SFT$\to$OT3-30K) counts every training stage from the first checkpoint of its block. An
front-loading effect is a model with the instruction and reasoning subset minus the same pre-training
dataset without it, at the same stage and context length, and a difference of gains subtracts one
model's change from another's. Brackets are 95\% intervals and $q$ is the Benjamini--Hochberg
$q$-value. A dash marks a cell without records.

\FloatBarrier

\subsection{Sample sizes and power}
\label{app:power}

The minimum detectable effect is the smallest difference that a paired
comparison of two models detects in 80\% of repeated experiments, at a
two-sided level of 0.05. We compute it by simulation for one outcome per item
and a sign-flip test, with a correlation of 0.3 between the two models'
outcomes on an item, at the references' own scores in
Table~\ref{tab:stat-summary}. This describes a single run of each model, so it
is an approximation for Table~\ref{tab:stat-summary}, which averages each item
over three seeds and uses the bootstrap. A smaller difference can still come
out significant, as AMC23 does there. It is about
\pstat{mde.a24} points on AIME24 and AIME25 ($n{=}30$), \pstat{mde.amc} on AMC23
($n{=}40$), \pstat{mde.gpqa} on GPQA-Diamond ($n{=}198$), \pstat{mde.he} on
HumanEval ($n{=}164$), \pstat{mde.mbpp} on MBPP ($n{=}500$), \pstat{mde.ife} on
IFEval ($n{=}769$), \pstat{mde.m500} on MATH500 ($n{=}500$), \pstat{mde.jee} on
JEEBench ($n{=}515$), \pstat{mde.gsm8k} on GSM8K ($n{=}1319$) and \pstat{mde.lcb}
on LiveCodeBench ($n{=}369$). It grows with the baseline score up to 50\%, so
it is larger for comparisons between stronger models. A non-significant result
on a small benchmark may reflect limited power and does not establish
equivalence, and the suite average and the large
mathematics and code benchmarks carry the statistical support for the claims of
Section~\ref{sec:phase1}.

\paragraph{The contest mathematics benchmarks.}
AIME24 and AIME25 contain 30 problems each and AMC23 contains 40, so their
percentage-point estimates are intrinsically imprecise and we do not base claims about effect size
on them. Where we quote them, as in the pretraining ablation of
Table~\ref{tab:ot3_pretrain_ablation}, where AIME24 and AIME25 fall to \ptwo{mvnoot3.ot3.a24} and
\ptwo{mvnoot3.ot3.a25}, the claim is whether a model clears the benchmark floor at all.

\FloatBarrier

\section{Phase~1: complete results}
\label{app:zoo}

This appendix gives every model after the Tulu3 SFT and DPO pipeline of
Section~\ref{sec:phase1}: the reasoning suite under Protocol~A (Table~\ref{tab:phase1_zoo_full}),
the language suite (Table~\ref{tab:lang_eval_table2}), and the matched-compute contrasts with
intervals (Table~\ref{tab:stat-summary}). The matched-compute models are pretrained on 300B
tokens under the same \texttt{open-sci-ref} recipe, so they differ only in their data. SmolLM2,
Qwen2.5 and Qwen3 are released models with \psetup{budget.smollm2.ratio.whole} to
\psetup{budget.qwen3.ratio.whole} times as many pretraining tokens (Table~\ref{tab:budget}) and
other architectures, so comparisons with them attribute differences to data and compute
jointly. Table~\ref{tab:phase1_zoo_full} gives both context variants of every model except
Qwen2.5 and Qwen3, which are evaluated at their released context only, and
Table~\ref{tab:phase1_zoo} in the main text shows one per family.

\subsection{Reasoning and language for all models}

\begin{table}[t]
\centering
\caption{Phase~1 (Tulu3 SFT and DPO) for all models at the 1.7B scale, both context variants where both were evaluated. This is the complete version of Table~\ref{tab:phase1_zoo}. Protocol~A (Appendix Table~\ref{tab:eval-settings-A}). Values are mean$\pm$SD over decoding seeds 42, 1234, and 2025. The table has two panels: (a) mathematics, (b) code, science and instruction following, and the suite average.}
\label{tab:phase1_zoo_full}
\footnotesize
\setlength{\tabcolsep}{4pt}
\begin{tabular}{lrrrrr}
\toprule
\multicolumn{6}{l}{\textbf{(a) Mathematics}} \\
\midrule
\textbf{Model} & \textbf{A24} & \textbf{A25} & \textbf{AMC} & \textbf{M500} & \textbf{GSM8K} \\
\midrule
\addlinespace[0.15em]
\multicolumn{6}{l}{\textit{Matched compute, 300B tokens, controlled comparison}} \\
\addlinespace[0.2em]
MixtureVitae & 0.0$\pm$0.00 & 7.8$\pm$5.09 & 5.0$\pm$0.00 & 17.8$\pm$0.72 & 54.1$\pm$0.00 \\
\quad $\to$ SFT & 0.0$\pm$0.00 & 0.0$\pm$0.00 & 12.5$\pm$0.00 & 29.5$\pm$0.23 & 49.9$\pm$0.00 \\
\quad $\to$ SFT $\to$ DPO & 0.0$\pm$0.00 & 3.3$\pm$0.00 & 10.8$\pm$1.44 & 30.5$\pm$0.12 & 50.2$\pm$0.00 \\
\midrule
\addlinespace[0.2em]
MixtureVitae-16K & 1.1$\pm$1.92 & 3.3$\pm$0.00 & 23.3$\pm$8.04 & 47.0$\pm$0.53 & 60.0$\pm$0.00 \\
\quad $\to$ SFT & 3.3$\pm$0.00 & 3.3$\pm$0.00 & 15.0$\pm$0.00 & 35.0$\pm$0.53 & 51.6$\pm$0.00 \\
\quad $\to$ SFT $\to$ DPO & 3.3$\pm$0.00 & 1.1$\pm$1.92 & 17.5$\pm$0.00 & 37.0$\pm$0.80 & 52.6$\pm$0.00 \\
\midrule
\addlinespace[0.2em]
Nemotron-CC-HQ & 0.0$\pm$0.00 & 0.0$\pm$0.00 & 0.0$\pm$0.00 & 0.2$\pm$0.00 & 4.1$\pm$0.00 \\
\quad $\to$ SFT & 0.0$\pm$0.00 & 0.0$\pm$0.00 & 5.0$\pm$0.00 & 3.1$\pm$0.23 & 6.8$\pm$0.00 \\
\quad $\to$ SFT $\to$ DPO & 0.0$\pm$0.00 & 0.0$\pm$0.00 & 2.5$\pm$0.00 & 3.5$\pm$0.42 & 8.0$\pm$0.00 \\
\midrule
\addlinespace[0.2em]
Nemotron-CC-HQ-16K & 0.0$\pm$0.00 & 0.0$\pm$0.00 & 0.0$\pm$0.00 & 2.8$\pm$0.35 & 8.2$\pm$0.00 \\
\quad $\to$ SFT & 0.0$\pm$0.00 & 0.0$\pm$0.00 & 0.0$\pm$0.00 & 2.9$\pm$0.31 & 8.6$\pm$0.00 \\
\quad $\to$ SFT $\to$ DPO & 0.0$\pm$0.00 & 0.0$\pm$0.00 & 2.5$\pm$0.00 & 2.5$\pm$0.12 & 7.7$\pm$0.00 \\
\midrule
\addlinespace[0.2em]
FineWeb-Edu & 0.0$\pm$0.00 & 0.0$\pm$0.00 & 0.0$\pm$0.00 & 0.0$\pm$0.00 & 3.2$\pm$0.00 \\
\quad $\to$ SFT & 0.0$\pm$0.00 & 0.0$\pm$0.00 & 0.0$\pm$0.00 & 2.1$\pm$0.12 & 7.1$\pm$0.00 \\
\quad $\to$ SFT $\to$ DPO & 0.0$\pm$0.00 & 0.0$\pm$0.00 & 2.5$\pm$0.00 & 1.7$\pm$0.31 & 6.7$\pm$0.00 \\
\midrule
\addlinespace[0.2em]
FineWeb-Edu-16K & 0.0$\pm$0.00 & 0.0$\pm$0.00 & 5.0$\pm$0.00 & 1.8$\pm$0.20 & 8.1$\pm$0.00 \\
\quad $\to$ SFT & 0.0$\pm$0.00 & 0.0$\pm$0.00 & 0.0$\pm$0.00 & 3.1$\pm$0.12 & 8.7$\pm$0.00 \\
\quad $\to$ SFT $\to$ DPO & 0.0$\pm$0.00 & 3.3$\pm$0.00 & 0.0$\pm$0.00 & 3.3$\pm$0.12 & 9.2$\pm$0.00 \\
\midrule
\addlinespace[0.2em]
DCLM & 0.0$\pm$0.00 & 0.0$\pm$0.00 & 0.0$\pm$0.00 & 0.2$\pm$0.00 & 3.0$\pm$0.00 \\
\quad $\to$ SFT & 0.0$\pm$0.00 & 0.0$\pm$0.00 & 0.0$\pm$0.00 & 0.8$\pm$0.00 & 5.2$\pm$0.00 \\
\quad $\to$ SFT $\to$ DPO & 0.0$\pm$0.00 & 0.0$\pm$0.00 & 1.7$\pm$1.44 & 1.1$\pm$0.23 & 4.6$\pm$0.00 \\
\midrule
\addlinespace[0.2em]
DCLM-16K & 0.0$\pm$0.00 & 0.0$\pm$0.00 & 1.7$\pm$1.44 & 1.5$\pm$0.12 & 5.8$\pm$0.00 \\
\quad $\to$ SFT & 0.0$\pm$0.00 & 0.0$\pm$0.00 & 0.8$\pm$1.44 & 1.3$\pm$0.12 & 7.2$\pm$0.00 \\
\quad $\to$ SFT $\to$ DPO & 0.0$\pm$0.00 & 0.0$\pm$0.00 & 0.0$\pm$0.00 & 1.4$\pm$0.00 & 7.1$\pm$0.00 \\
\midrule
\addlinespace[0.2em]
Comma0.1 & 0.0$\pm$0.00 & 0.0$\pm$0.00 & 0.0$\pm$0.00 & 0.0$\pm$0.00 & 5.5$\pm$0.00 \\
\quad $\to$ SFT & 0.0$\pm$0.00 & 0.0$\pm$0.00 & 0.0$\pm$0.00 & 2.5$\pm$0.23 & 9.3$\pm$0.00 \\
\quad $\to$ SFT $\to$ DPO & 0.0$\pm$0.00 & 0.0$\pm$0.00 & 0.0$\pm$0.00 & 2.5$\pm$0.31 & 9.7$\pm$0.00 \\
\midrule
\addlinespace[0.2em]
Comma0.1-16K & 0.0$\pm$0.00 & 0.0$\pm$0.00 & 1.7$\pm$1.44 & 2.8$\pm$0.35 & 12.2$\pm$0.00 \\
\quad $\to$ SFT & 0.0$\pm$0.00 & 0.0$\pm$0.00 & 2.5$\pm$0.00 & 2.5$\pm$0.12 & 6.9$\pm$0.00 \\
\quad $\to$ SFT $\to$ DPO & 0.0$\pm$0.00 & 0.0$\pm$0.00 & 2.5$\pm$0.00 & 2.1$\pm$0.12 & 6.7$\pm$0.00 \\
\midrule
\addlinespace[0.15em]
\multicolumn{6}{l}{\textit{External open-weights references, 11--36T tokens, uncontrolled}} \\
\addlinespace[0.2em]
SmolLM2 & 0.0$\pm$0.00 & 0.0$\pm$0.00 & 0.0$\pm$0.00 & 0.0$\pm$0.00 & 29.3$\pm$0.00 \\
\quad $\to$ SFT & 0.0$\pm$0.00 & 0.0$\pm$0.00 & 2.5$\pm$2.50 & 6.3$\pm$0.12 & 33.3$\pm$0.00 \\
\quad $\to$ SFT $\to$ DPO & 1.1$\pm$1.92 & 0.0$\pm$0.00 & 1.7$\pm$1.44 & 8.3$\pm$0.46 & 33.0$\pm$0.00 \\
\midrule
\addlinespace[0.2em]
SmolLM2-16K & 0.0$\pm$0.00 & 0.0$\pm$0.00 & 0.8$\pm$1.44 & 11.8$\pm$0.92 & 31.9$\pm$0.00 \\
\quad $\to$ SFT & 0.0$\pm$0.00 & 0.0$\pm$0.00 & 1.7$\pm$1.44 & 9.6$\pm$0.20 & 32.8$\pm$0.00 \\
\quad $\to$ SFT $\to$ DPO & 0.0$\pm$0.00 & 0.0$\pm$0.00 & 3.3$\pm$1.44 & 9.6$\pm$0.53 & 33.8$\pm$0.00 \\
\midrule
\addlinespace[0.2em]
Qwen2.5 & 0.0$\pm$0.00 & 0.0$\pm$0.00 & 0.0$\pm$0.00 & 0.2$\pm$0.35 & 61.9$\pm$0.00 \\
\quad $\to$ SFT & 3.3$\pm$0.00 & 0.0$\pm$0.00 & 8.3$\pm$1.44 & 18.8$\pm$0.69 & 39.0$\pm$0.00 \\
\quad $\to$ SFT $\to$ DPO & 2.2$\pm$1.92 & 0.0$\pm$0.00 & 10.0$\pm$2.50 & 21.2$\pm$1.00 & 40.4$\pm$0.00 \\
\midrule
\addlinespace[0.2em]
Qwen3 & 3.3$\pm$0.00 & 2.2$\pm$1.92 & 20.8$\pm$3.82 & 48.0$\pm$0.35 & 71.6$\pm$0.00 \\
\quad $\to$ SFT & 0.0$\pm$0.00 & 0.0$\pm$0.00 & 16.7$\pm$2.89 & 28.2$\pm$0.35 & 69.4$\pm$0.00 \\
\quad $\to$ SFT $\to$ DPO & 0.0$\pm$0.00 & 0.0$\pm$0.00 & 8.3$\pm$1.44 & 31.2$\pm$1.06 & 69.8$\pm$0.00 \\
\bottomrule
\end{tabular}
\end{table}

\begin{table}[t]
\ContinuedFloat
\centering
\caption{(Continued) Panel (b), code, science and instruction following, and the suite average.}
\footnotesize
\setlength{\tabcolsep}{4pt}
\begin{tabular}{lrrrrrrr}
\toprule
\multicolumn{8}{l}{\textbf{(b) Code, science and instruction following, and the suite average}} \\
\midrule
\textbf{Model} & \textbf{HE} & \textbf{LCB} & \textbf{MBPP} & \textbf{GPQA} & \textbf{JEE} & \textbf{IFE} & \textbf{Avg} \\
\midrule
\addlinespace[0.15em]
\multicolumn{8}{l}{\textit{Matched compute, 300B tokens, controlled comparison}} \\
\addlinespace[0.2em]
MixtureVitae & 13.6$\pm$0.93 & 7.7$\pm$0.16 & 19.5$\pm$0.12 & 24.4$\pm$0.77 & 2.9$\pm$0.51 & 34.7$\pm$0.13 & 17.0$\pm$0.38 \\
\quad $\to$ SFT & 44.3$\pm$0.70 & 1.2$\pm$0.16 & 39.9$\pm$0.23 & 20.7$\pm$0.87 & 3.7$\pm$0.55 & 48.0$\pm$0.08 & 22.7$\pm$0.14 \\
\quad $\to$ SFT $\to$ DPO & 47.4$\pm$0.35 & 1.0$\pm$0.16 & 41.2$\pm$0.20 & 21.2$\pm$0.00 & 4.5$\pm$0.34 & 49.8$\pm$0.08 & 23.6$\pm$0.17 \\
\midrule
\addlinespace[0.2em]
MixtureVitae-16K & 54.1$\pm$0.35 & 11.5$\pm$0.16 & 40.1$\pm$0.23 & 23.4$\pm$0.29 & 8.0$\pm$0.24 & 47.7$\pm$0.34 & 29.1$\pm$0.69 \\
\quad $\to$ SFT & 54.1$\pm$0.35 & 9.7$\pm$0.16 & 40.4$\pm$0.35 & 23.4$\pm$0.29 & 5.1$\pm$0.27 & 51.9$\pm$0.46 & 26.6$\pm$0.11 \\
\quad $\to$ SFT $\to$ DPO & 52.6$\pm$0.70 & 9.4$\pm$0.31 & 40.3$\pm$0.12 & 23.4$\pm$0.29 & 6.2$\pm$0.20 & 52.6$\pm$0.60 & 26.9$\pm$0.04 \\
\midrule
\addlinespace[0.2em]
Nemotron-CC-HQ & 0.0$\pm$0.00 & 0.0$\pm$0.00 & 2.4$\pm$0.00 & 5.7$\pm$0.29 & 0.0$\pm$0.00 & 29.2$\pm$0.08 & 3.8$\pm$0.02 \\
\quad $\to$ SFT & 4.9$\pm$0.00 & 0.0$\pm$0.00 & 5.5$\pm$0.23 & 20.2$\pm$0.00 & 2.0$\pm$0.17 & 38.1$\pm$0.33 & 7.8$\pm$0.04 \\
\quad $\to$ SFT $\to$ DPO & 6.1$\pm$0.00 & 0.0$\pm$0.00 & 5.1$\pm$0.12 & 21.2$\pm$0.00 & 2.7$\pm$0.66 & 39.3$\pm$0.40 & 8.0$\pm$0.07 \\
\midrule
\addlinespace[0.2em]
Nemotron-CC-HQ-16K & 1.8$\pm$0.00 & 0.0$\pm$0.00 & 5.7$\pm$0.31 & 22.7$\pm$0.51 & 5.6$\pm$1.04 & 39.0$\pm$0.13 & 7.8$\pm$0.07 \\
\quad $\to$ SFT & 5.3$\pm$0.35 & 0.0$\pm$0.00 & 5.9$\pm$0.12 & 22.2$\pm$0.87 & 1.2$\pm$0.08 & 42.9$\pm$0.13 & 8.1$\pm$0.11 \\
\quad $\to$ SFT $\to$ DPO & 5.3$\pm$0.35 & 0.0$\pm$0.00 & 5.3$\pm$0.12 & 23.4$\pm$1.17 & 1.7$\pm$0.37 & 43.3$\pm$0.42 & 8.3$\pm$0.06 \\
\midrule
\addlinespace[0.2em]
FineWeb-Edu & 0.0$\pm$0.00 & 0.0$\pm$0.00 & 0.0$\pm$0.00 & 25.1$\pm$0.58 & 0.0$\pm$0.00 & 34.7$\pm$0.00 & 5.7$\pm$0.05 \\
\quad $\to$ SFT & 2.4$\pm$0.00 & 0.0$\pm$0.00 & 2.3$\pm$0.23 & 26.9$\pm$0.58 & 1.6$\pm$0.46 & 34.1$\pm$0.00 & 6.9$\pm$0.08 \\
\quad $\to$ SFT $\to$ DPO & 2.4$\pm$0.00 & 0.0$\pm$0.00 & 1.9$\pm$0.12 & 25.9$\pm$0.29 & 1.6$\pm$0.17 & 33.9$\pm$0.45 & 7.0$\pm$0.06 \\
\midrule
\addlinespace[0.2em]
FineWeb-Edu-16K & 3.7$\pm$0.00 & 0.0$\pm$0.00 & 1.7$\pm$0.23 & 25.4$\pm$0.29 & 7.9$\pm$1.02 & 38.1$\pm$0.65 & 8.3$\pm$0.10 \\
\quad $\to$ SFT & 4.9$\pm$0.00 & 0.0$\pm$0.00 & 2.5$\pm$0.23 & 23.6$\pm$0.58 & 2.4$\pm$0.40 & 39.2$\pm$0.27 & 7.7$\pm$0.07 \\
\quad $\to$ SFT $\to$ DPO & 4.9$\pm$0.00 & 0.1$\pm$0.16 & 2.5$\pm$0.12 & 23.9$\pm$0.29 & 2.7$\pm$0.54 & 40.7$\pm$0.53 & 8.2$\pm$0.07 \\
\midrule
\addlinespace[0.2em]
DCLM & 0.0$\pm$0.00 & 0.0$\pm$0.00 & 0.0$\pm$0.00 & 19.5$\pm$0.77 & 0.0$\pm$0.00 & 37.0$\pm$0.08 & 5.4$\pm$0.08 \\
\quad $\to$ SFT & 6.7$\pm$0.00 & 0.0$\pm$0.00 & 5.4$\pm$0.35 & 21.7$\pm$0.00 & 1.1$\pm$0.49 & 39.5$\pm$0.23 & 7.3$\pm$0.02 \\
\quad $\to$ SFT $\to$ DPO & 6.7$\pm$0.00 & 0.0$\pm$0.00 & 5.6$\pm$0.00 & 20.7$\pm$0.00 & 0.5$\pm$0.03 & 41.3$\pm$0.08 & 7.5$\pm$0.15 \\
\midrule
\addlinespace[0.2em]
DCLM-16K & 0.4$\pm$0.35 & 0.3$\pm$0.00 & 4.4$\pm$0.00 & 23.7$\pm$0.00 & 5.0$\pm$0.16 & 39.2$\pm$0.15 & 7.5$\pm$0.13 \\
\quad $\to$ SFT & 6.3$\pm$0.35 & 0.0$\pm$0.00 & 4.9$\pm$0.12 & 25.4$\pm$0.29 & 1.1$\pm$0.12 & 41.9$\pm$0.53 & 8.1$\pm$0.19 \\
\quad $\to$ SFT $\to$ DPO & 6.1$\pm$0.00 & 0.0$\pm$0.00 & 4.9$\pm$0.12 & 25.8$\pm$0.51 & 1.1$\pm$0.56 & 44.1$\pm$0.45 & 8.2$\pm$0.08 \\
\midrule
\addlinespace[0.2em]
Comma0.1 & 7.9$\pm$0.00 & 0.0$\pm$0.00 & 8.8$\pm$0.20 & 20.2$\pm$1.34 & 0.0$\pm$0.00 & 38.4$\pm$0.00 & 7.3$\pm$0.12 \\
\quad $\to$ SFT & 15.2$\pm$0.00 & 0.2$\pm$0.16 & 22.5$\pm$0.46 & 25.6$\pm$0.29 & 3.9$\pm$0.25 & 42.4$\pm$0.08 & 11.1$\pm$0.08 \\
\quad $\to$ SFT $\to$ DPO & 15.2$\pm$0.00 & 0.6$\pm$0.16 & 22.7$\pm$0.12 & 26.8$\pm$1.34 & 3.9$\pm$0.49 & 44.7$\pm$0.53 & 11.5$\pm$0.07 \\
\midrule
\addlinespace[0.2em]
Comma0.1-16K & 13.4$\pm$0.00 & 0.0$\pm$0.00 & 16.0$\pm$0.20 & 25.8$\pm$1.01 & 7.8$\pm$0.19 & 41.9$\pm$0.64 & 11.1$\pm$0.22 \\
\quad $\to$ SFT & 16.5$\pm$0.00 & 0.2$\pm$0.31 & 25.2$\pm$0.35 & 23.2$\pm$0.00 & 4.8$\pm$0.66 & 47.2$\pm$0.08 & 11.7$\pm$0.04 \\
\quad $\to$ SFT $\to$ DPO & 17.1$\pm$0.00 & 0.0$\pm$0.00 & 25.9$\pm$0.31 & 23.4$\pm$0.29 & 5.1$\pm$0.12 & 48.8$\pm$0.68 & 12.0$\pm$0.04 \\
\midrule
\addlinespace[0.15em]
\multicolumn{8}{l}{\textit{External open-weights references, 11--36T tokens, uncontrolled}} \\
\addlinespace[0.2em]
SmolLM2 & 0.0$\pm$0.00 & 0.0$\pm$0.00 & 1.9$\pm$0.12 & 15.7$\pm$1.01 & 0.0$\pm$0.00 & 31.5$\pm$0.23 & 7.1$\pm$0.08 \\
\quad $\to$ SFT & 30.9$\pm$0.70 & 1.6$\pm$0.00 & 37.2$\pm$0.20 & 24.7$\pm$1.01 & 3.7$\pm$0.37 & 49.5$\pm$0.40 & 17.2$\pm$0.34 \\
\quad $\to$ SFT $\to$ DPO & 30.9$\pm$1.76 & 1.7$\pm$0.16 & 37.7$\pm$0.42 & 25.8$\pm$0.87 & 4.4$\pm$0.30 & 50.4$\pm$0.46 & 17.7$\pm$0.19 \\
\midrule
\addlinespace[0.2em]
SmolLM2-16K & 24.0$\pm$0.35 & 0.1$\pm$0.16 & 36.5$\pm$0.12 & 24.6$\pm$0.29 & 7.6$\pm$0.39 & 47.4$\pm$0.15 & 16.8$\pm$0.06 \\
\quad $\to$ SFT & 32.9$\pm$0.61 & 3.1$\pm$0.31 & 37.5$\pm$0.23 & 24.9$\pm$1.91 & 4.7$\pm$0.72 & 52.9$\pm$0.39 & 18.2$\pm$0.03 \\
\quad $\to$ SFT $\to$ DPO & 32.3$\pm$1.06 & 3.2$\pm$0.16 & 36.9$\pm$0.50 & 26.3$\pm$0.00 & 5.4$\pm$0.69 & 54.9$\pm$0.08 & 18.7$\pm$0.18 \\
\midrule
\addlinespace[0.2em]
Qwen2.5 & 5.7$\pm$0.70 & 0.0$\pm$0.00 & 0.1$\pm$0.12 & 11.1$\pm$1.82 & 0.3$\pm$0.10 & 29.9$\pm$0.34 & 9.9$\pm$0.15 \\
\quad $\to$ SFT & 51.0$\pm$0.35 & 3.6$\pm$0.16 & 44.3$\pm$0.23 & 29.0$\pm$0.77 & 6.1$\pm$0.54 & 54.0$\pm$0.33 & 23.4$\pm$0.08 \\
\quad $\to$ SFT $\to$ DPO & 55.7$\pm$0.70 & 3.3$\pm$0.00 & 44.5$\pm$0.23 & 27.9$\pm$0.58 & 8.0$\pm$0.64 & 58.6$\pm$0.67 & 24.7$\pm$0.44 \\
\midrule
\addlinespace[0.2em]
Qwen3 & 64.2$\pm$0.93 & 1.8$\pm$1.03 & 46.5$\pm$0.81 & 25.1$\pm$0.77 & 18.0$\pm$0.76 & 36.4$\pm$0.26 & 30.7$\pm$0.28 \\
\quad $\to$ SFT & 67.1$\pm$0.61 & 4.4$\pm$0.56 & 54.3$\pm$0.58 & 33.0$\pm$1.05 & 11.9$\pm$0.54 & 61.4$\pm$0.26 & 31.5$\pm$0.33 \\
\quad $\to$ SFT $\to$ DPO & 67.7$\pm$0.61 & 4.1$\pm$0.47 & 54.7$\pm$0.23 & 31.3$\pm$0.87 & 13.3$\pm$1.25 & 64.9$\pm$1.47 & 31.4$\pm$0.23 \\
\bottomrule
\end{tabular}
\end{table}

\FloatBarrier

On the reasoning suite, MV-16K leads every matched-compute reference at every stage. After
DPO it is ahead of SmolLM2-16K and Qwen2.5 and below Qwen3, which has
\psetup{budget.qwen3.ratio.whole} times its pretraining tokens. On the language suite, Phase~1
barely moves any model: MV stays at \plang{main.mv.avg.range} mean accuracy across its three
stages and MV-16K at \plang{main.mv16k.avg.range}, above Comma0.1
(\plang{main.comma.avg.range}) and below FineWeb-Edu (\plang{main.fineweb.avg.range}),
DCLM-16K (\plang{main.dclm16k.avg.range}), Nemotron-CC-HQ (\plang{main.nemotron.avg.range}, and
\plang{main.nemotron16k.avg.range} at 16K) and the external references. MV is ahead of
FineWeb-Edu and DCLM-16K on BoolQ, CommonsenseQA and MMLU and behind them and Nemotron-CC-HQ on
HellaSwag, COPA and LAMBADA.

\begin{table}[htbp]
\centering
\caption{Full language suite results for the main 1.7B comparison. Phase 1 Tulu3 SFT/DPO leaves language scores largely unchanged, with MixtureVitae matching FineWeb-Edu, trailing Nemotron, and remaining below the more heavily pretrained external baselines. Each value is one run, printed with one decimal, and Avg is the mean of the eleven tasks.}
\label{tab:lang_eval_table2}
\scriptsize
\setlength{\tabcolsep}{2pt}
\begin{tabular}{lrrrrrrrrrrrr}
\toprule
\textbf{Model} & \textbf{ARC-C} & \textbf{ARC-E} & \textbf{BoolQ} & \textbf{CSQA} & \textbf{COPA} & \textbf{HellaS} & \textbf{LAMBADA} & \textbf{MMLU} & \textbf{OBQA} & \textbf{PIQA} & \textbf{WinoG} & \textbf{Avg} \\
\midrule
Comma0.1 & 36.2 & 63.1 & 63.2 & 20.4 & 70.0 & 53.5 & 54.5 & 26.5 & 32.6 & 71.2 & 59.3 & 50.0 \\
\quad $\to$SFT & 36.5 & 64.6 & 64.1 & 20.3 & 74.0 & 54.0 & 57.0 & 27.2 & 33.2 & 71.9 & 60.9 & 51.3 \\
\quad $\to$SFT $\to$DPO & 36.7 & 64.7 & 64.7 & 20.5 & 74.0 & 54.2 & 57.3 & 27.2 & 33.2 & 71.9 & 60.9 & 51.4 \\
\midrule
\addlinespace[0.3em]
MV & 40.3 & 70.9 & 73.5 & 51.4 & 71.0 & 54.5 & 48.1 & 41.9 & 34.2 & 70.4 & 57.8 & 55.8 \\
\quad $\to$SFT & 38.8 & 70.2 & 73.2 & 49.6 & 70.0 & 55.7 & 49.6 & 42.7 & 34.4 & 70.0 & 58.2 & 55.7 \\
\quad $\to$SFT $\to$DPO & 38.8 & 70.2 & 73.2 & 50.0 & 71.0 & 55.8 & 49.8 & 42.7 & 34.4 & 70.0 & 58.2 & 55.8 \\
\midrule
\addlinespace[0.3em]
MV-16k & 41.6 & 71.4 & 72.6 & 48.8 & 67.0 & 53.1 & 49.4 & 41.1 & 31.8 & 69.7 & 57.9 & 55.0 \\
\quad $\to$SFT & 39.2 & 70.2 & 72.9 & 50.4 & 69.0 & 54.9 & 50.0 & 41.9 & 34.2 & 69.9 & 57.5 & 55.5 \\
\quad $\to$SFT $\to$DPO & 39.2 & 70.5 & 72.9 & 50.3 & 69.0 & 55.0 & 50.2 & 42.0 & 34.4 & 69.8 & 57.4 & 55.5 \\
\midrule
\addlinespace[0.3em]
Qwen2.5-1.5B & 53.8 & 80.5 & 78.4 & 75.8 & 83.0 & 68.0 & 63.0 & 61.0 & 40.8 & 77.1 & 63.4 & 67.7 \\
\quad $\to$SFT & 51.2 & 79.0 & 69.0 & 76.6 & 82.0 & 68.0 & 60.7 & 60.5 & 39.4 & 77.0 & 62.4 & 66.0 \\
\quad $\to$SFT $\to$DPO & 51.6 & 79.1 & 69.3 & 76.6 & 82.0 & 68.4 & 60.6 & 60.6 & 39.2 & 77.0 & 62.4 & 66.1 \\
\midrule
\addlinespace[0.3em]
Qwen3-1.7B & 54.0 & 82.2 & 82.6 & 75.8 & 82.0 & 67.1 & 63.9 & 62.7 & 39.0 & 76.6 & 64.4 & 68.2 \\
\quad $\to$SFT & 53.0 & 80.7 & 82.6 & 76.5 & 80.0 & 67.7 & 61.9 & 62.9 & 38.6 & 76.1 & 63.9 & 67.6 \\
\quad $\to$SFT $\to$DPO & 53.5 & 80.9 & 82.7 & 76.4 & 81.0 & 68.3 & 61.9 & 63.0 & 39.0 & 76.3 & 63.6 & 67.9 \\
\midrule
\addlinespace[0.3em]
SmolLM2-1.7B & 53.6 & 79.6 & 74.3 & 60.5 & 83.0 & 73.1 & 67.7 & 50.4 & 44.6 & 78.9 & 66.1 & 66.5 \\
\quad $\to$SFT & 52.4 & 80.5 & 74.9 & 60.2 & 85.0 & 73.8 & 69.7 & 49.2 & 43.8 & 78.7 & 67.1 & 66.8 \\
\quad $\to$SFT $\to$DPO & 53.0 & 80.7 & 74.8 & 60.5 & 85.0 & 74.1 & 69.8 & 49.3 & 43.6 & 78.7 & 67.0 & 67.0 \\
\midrule
\addlinespace[0.3em]
FineWeb-Edu & 48.5 & 76.9 & 64.9 & 21.1 & 82.0 & 67.1 & 55.7 & 26.1 & 42.4 & 77.1 & 62.4 & 56.7 \\
\quad $\to$SFT & 48.1 & 78.5 & 65.9 & 19.7 & 83.0 & 67.6 & 59.2 & 27.0 & 41.8 & 77.0 & 63.2 & 57.4 \\
\quad $\to$SFT $\to$DPO & 48.4 & 78.5 & 65.9 & 19.7 & 83.0 & 67.8 & 59.3 & 26.9 & 42.0 & 77.1 & 63.4 & 57.5 \\
\midrule
\addlinespace[0.3em]
Nemotron & 52.4 & 80.9 & 77.4 & 48.6 & 85.0 & 71.5 & 58.0 & 46.4 & 42.0 & 78.7 & 65.0 & 64.2 \\
\quad $\to$SFT & 52.3 & 80.8 & 78.3 & 47.8 & 84.0 & 72.6 & 61.3 & 45.1 & 41.8 & 79.1 & 65.4 & 64.4 \\
\quad $\to$SFT $\to$DPO & 52.5 & 80.9 & 78.4 & 47.8 & 84.0 & 72.8 & 61.4 & 45.1 & 41.8 & 79.1 & 65.4 & 64.5 \\
\midrule
\addlinespace[0.3em]
Nemotron-16k & 52.0 & 80.7 & 77.1 & 50.6 & 83.0 & 70.0 & 60.1 & 46.5 & 41.8 & 78.1 & 64.6 & 64.1 \\
\quad $\to$SFT & 52.0 & 80.0 & 78.1 & 52.2 & 83.0 & 71.9 & 60.2 & 46.8 & 41.4 & 78.5 & 64.2 & 64.4 \\
\quad $\to$SFT $\to$DPO & 52.0 & 80.3 & 78.0 & 52.7 & 83.0 & 72.3 & 60.5 & 46.7 & 41.4 & 78.2 & 64.8 & 64.5 \\
\midrule
\addlinespace[0.3em]
DCLM-16k & 45.2 & 75.3 & 72.3 & 20.6 & 88.0 & 68.7 & 68.9 & 23.4 & 39.8 & 78.1 & 66.1 & 58.8 \\
\quad $\to$SFT & 41.6 & 73.4 & 70.5 & 20.1 & 89.0 & 71.1 & 69.5 & 24.8 & 39.0 & 78.5 & 66.2 & 58.5 \\
\quad $\to$SFT $\to$DPO & 41.4 & 73.3 & 70.3 & 20.6 & 88.0 & 71.2 & 69.7 & 25.0 & 39.2 & 78.6 & 66.1 & 58.5 \\
\bottomrule
\end{tabular}
\end{table}

\FloatBarrier

\subsection{Matched-compute contrasts after Phase~1}

Table~\ref{tab:stat-summary} tests MV-16K against the two closest matched-compute references,
Comma0.1-16K and Nemotron-CC-HQ-16K, benchmark by benchmark after Tulu3 SFT and on the suite
average after SFT and after DPO. On the suite average MV is ahead by
\pstat{mc.sft.comma.suite} [\pstat{mc.sft.comma.suite.lo}, \pstat{mc.sft.comma.suite.hi}] and
\pstat{mc.sft.nemotron.suite} [\pstat{mc.sft.nemotron.suite.lo},
\pstat{mc.sft.nemotron.suite.hi}] points after SFT, and with the four domains weighted equally,
or with any one of them left out, by \pstat{mc.sft.reweighted.min} to
\pstat{mc.sft.reweighted.max} points. The lead comes from mathematics and code: MATH500,
GSM8K, HumanEval, MBPP and LiveCodeBench differ significantly against both references, while
GPQA-Diamond does not differ, and on AIME24 and AIME25 the models are one problem apart. These
contrasts compare single checkpoints, so they do not include the variation
between pretraining runs (Appendix~\ref{app:stats}).

\begin{table}[t]
\centering
\caption{Phase~1 matched-compute contrasts under Protocol~A at 16K context. Differences are MV minus the reference, in points, so positive values favour MV. Each item is scored as its mean over the three decoding seeds, and the 95\% intervals come from the paired item-level bootstrap of Appendix~\ref{app:stats}, with items resampled within each benchmark and IFEval's prompts with all their instructions. This table uses 20{,}000 replicates rather than 2{,}000, so that its $q$-values are not limited by the smallest $p$-value the bootstrap can give. $q$ is the Benjamini--Hochberg adjusted $q$-value, computed within each column for the per-task rows, over the four suite average rows, and over the ten reweighted rows. The reweighted rows recompute the suite average after SFT with the four domains of Table~\ref{tab:eval-settings-A} weighted equally, or with one domain left out, as Table~\ref{tab:domain_robustness} does for the front-loading study. $n$ is the number of scored items: HumanEval counts its 164 Python problems and IFEval the 769 instructions of its 500 prompts. A dash marks a benchmark on which both models score zero on every item, which is not tested.}
\label{tab:stat-summary}
\footnotesize
\setlength{\tabcolsep}{3pt}
\begin{tabular}{@{}l r c l r c l@{}}
\toprule
 & \multicolumn{3}{c}{MV $-$ Comma0.1} & \multicolumn{3}{c}{MV $-$ Nemotron-CC-HQ} \\
\cmidrule(l{4pt}r{4pt}){2-4} \cmidrule(l{4pt}r{4pt}){5-7}
Task & $\Delta$ pp & 95\% CI & $q$ & $\Delta$ pp & 95\% CI & $q$ \\
\midrule
\multicolumn{7}{@{}l}{\emph{Per task, after Tulu3 SFT}} \\
AIME24 ($n{=}30$) & $+3.3$ & $[+0.0,\,+10.0]$ & $0.793$ & $+3.3$ & $[+0.0,\,+10.0]$ & $0.792$ \\
AIME25 ($n{=}30$) & $+3.3$ & $[+0.0,\,+10.0]$ & $0.793$ & $+3.3$ & $[+0.0,\,+10.0]$ & $0.792$ \\
AMC23 ($n{=}40$) & $+12.5$ & $[+2.5,\,+22.5]$ & $0.017$ & $+15.0$ & $[+5.0,\,+27.5]$ & $0.003$ \\
MATH500 ($n{=}500$) & $+32.5$ & $[+28.3,\,+36.7]$ & $<0.001$ & $+32.1$ & $[+28.0,\,+36.1]$ & $<0.001$ \\
GSM8K ($n{=}1319$) & $+44.7$ & $[+41.9,\,+47.5]$ & $<0.001$ & $+43.0$ & $[+40.1,\,+45.9]$ & $<0.001$ \\
HumanEval ($n{=}164$) & $+37.6$ & $[+29.9,\,+45.3]$ & $<0.001$ & $+48.8$ & $[+41.1,\,+56.7]$ & $<0.001$ \\
LiveCodeBench ($n{=}369$) & $+9.5$ & $[+6.6,\,+12.6]$ & $<0.001$ & $+9.7$ & $[+6.8,\,+12.7]$ & $<0.001$ \\
MBPP ($n{=}500$) & $+15.2$ & $[+11.0,\,+19.5]$ & $<0.001$ & $+34.5$ & $[+30.2,\,+38.9]$ & $<0.001$ \\
GPQA-Diamond ($n{=}198$) & $+0.2$ & $[-7.9,\,+8.2]$ & $0.971$ & $+1.2$ & $[-7.2,\,+9.6]$ & $0.792$ \\
JEEBench ($n{=}515$) & $+0.3$ & $[-1.3,\,+2.0]$ & $0.793$ & $+3.9$ & $[+2.4,\,+5.6]$ & $<0.001$ \\
IFEval ($n{=}769$) & $+4.7$ & $[+0.7,\,+8.6]$ & $0.033$ & $+9.0$ & $[+5.3,\,+12.8]$ & $<0.001$ \\
\midrule
\multicolumn{7}{@{}l}{\emph{Eleven-task suite average}} \\
Tulu3 SFT, 16K & $+14.9$ & $[+13.2,\,+16.7]$ & $<0.001$ & $+18.5$ & $[+16.7,\,+20.4]$ & $<0.001$ \\
SFT$\to$DPO, 16K & $+15.0$ & $[+13.3,\,+16.7]$ & $<0.001$ & $+18.6$ & $[+16.8,\,+20.4]$ & $<0.001$ \\
\midrule
\multicolumn{7}{@{}l}{\emph{Suite average reweighted, after Tulu3 SFT}} \\
Equal-domain average & $+11.2$ & $[+9.5,\,+13.0]$ & $<0.001$ & $+15.5$ & $[+13.7,\,+17.3]$ & $<0.001$ \\
Drop math domain & $+11.2$ & $[+9.1,\,+13.4]$ & $<0.001$ & $+17.9$ & $[+15.7,\,+20.0]$ & $<0.001$ \\
Drop code domain & $+12.7$ & $[+10.6,\,+15.0]$ & $<0.001$ & $+13.9$ & $[+11.7,\,+16.2]$ & $<0.001$ \\
Drop science domain & $+18.2$ & $[+16.2,\,+20.2]$ & $<0.001$ & $+22.1$ & $[+20.2,\,+24.2]$ & $<0.001$ \\
Drop instruction domain & $+15.9$ & $[+14.1,\,+17.9]$ & $<0.001$ & $+19.5$ & $[+17.6,\,+21.5]$ & $<0.001$ \\
\bottomrule
\end{tabular}
\end{table}

\FloatBarrier

\section{Front-loading across pre-training datasets}
\label{app:factorial}

The front-loading study of Section~\ref{sec:factorial} pretrains each of four pre-training datasets,
the web part of MixtureVitae, Comma0.1, Nemotron-CC-HQ and FineWeb-Edu, with and without the
instruction and reasoning subset of Appendix~\ref{app:subset}, and passes every base through the
same 16K extension and Phase~1. Comma0.1 is the second permissive pre-training dataset. Four cells are
models of Table~\ref{tab:phase1_zoo}: MixtureVitae with enrichment, which is the main MV model,
and Comma0.1, Nemotron-CC-HQ and FineWeb-Edu without it. Every reasoning result of this appendix
is under Protocol~A, as the mean and sample SD over decoding seeds 42, 1234 and 2025.
Table~\ref{tab:factorial} summarizes the study: the reasoning suite average of every model at
every stage, and the language average of its 4K pretrained base and 16K extended checkpoint.
Figure~\ref{fig:factorial} in the main text shows its SFT columns.

\paragraph{Robustness to how the suite is weighted.}
The eleven-task average weights mathematics at \psetup{domain.math.weight}\% and code at
\psetup{domain.code.weight}\%. Table~\ref{tab:domain_robustness} recomputes the enrichment
effects and the pre-training dataset contrasts at 16K after SFT under an equal-domain average and with
each domain left out in turn. Under every view, each front-loading effect and each
pre-training dataset contrast stays positive, although their sizes change.

\begin{table}[t]
\centering
\caption{\textbf{Front-loading across pre-training datasets at 300B pretraining tokens.} Each row is one 1.7B model trained under the identical \texttt{open-sci-ref} configuration, differing only in the pre-training dataset and in whether the MixtureVitae instruction and reasoning subset is included. Base, SFT and DPO: the eleven-task reasoning suite average under Protocol~A (Appendix Table~\ref{tab:eval-settings-A}), mean$\pm$SD over decoding seeds 42, 1234 and 2025. Language: the eleven-task understanding suite on the base checkpoint of the block, one seed. Tables~\ref{tab:contrasts} and~\ref{tab:contrasts_language} give the front-loading effects with 95\% intervals.}
\label{tab:factorial}
\small
\setlength{\tabcolsep}{5pt}
\begin{tabular}{@{}llrrrr@{}}
\toprule
\textbf{Pre-training dataset} & \textbf{Enriched} & \textbf{Base} & \textbf{SFT} & \textbf{DPO} & \textbf{Language} \\
\midrule
\multicolumn{6}{@{}l}{\emph{4K context}} \\
MixtureVitae \emph{(permissive)} & No & 7.3$\pm$0.03 & 10.9$\pm$0.02 & 11.2$\pm$0.08 & 51.0 \\
 & Yes & 17.0$\pm$0.38 & 22.7$\pm$0.14 & 23.6$\pm$0.17 & 55.8 \\
\addlinespace[0.2em]
Comma0.1 \emph{(permissive)} & No & 7.3$\pm$0.12 & 11.1$\pm$0.08 & 11.5$\pm$0.07 & 50.0 \\
 & Yes & 27.4$\pm$0.14 & 25.4$\pm$0.27 & 26.7$\pm$0.30 & 56.6 \\
\addlinespace[0.2em]
Nemotron-CC-HQ & No & 3.8$\pm$0.02 & 7.8$\pm$0.04 & 8.0$\pm$0.07 & 64.2 \\
 & Yes & 22.1$\pm$0.22 & 21.9$\pm$0.13 & 22.8$\pm$0.25 & 64.6 \\
\addlinespace[0.2em]
FineWeb-Edu & No & 5.7$\pm$0.05 & 6.9$\pm$0.08 & 7.0$\pm$0.06 & 56.7 \\
 & Yes & 24.4$\pm$0.05 & 22.0$\pm$0.14 & 22.4$\pm$0.08 & 62.8 \\
\midrule
\multicolumn{6}{@{}l}{\emph{16K context}} \\
MixtureVitae \emph{(permissive)} & No & 11.3$\pm$0.03 & 11.5$\pm$0.02 & 11.7$\pm$0.13 & 50.8 \\
 & Yes & 29.1$\pm$0.69 & 26.6$\pm$0.11 & 26.9$\pm$0.04 & 55.0 \\
\addlinespace[0.2em]
Comma0.1 \emph{(permissive)} & No & 11.1$\pm$0.22 & 11.7$\pm$0.04 & 12.0$\pm$0.04 & 52.1 \\
 & Yes & 27.5$\pm$0.34 & 25.3$\pm$0.13 & 25.4$\pm$0.27 & 57.0 \\
\addlinespace[0.2em]
Nemotron-CC-HQ & No & 7.8$\pm$0.07 & 8.1$\pm$0.11 & 8.3$\pm$0.06 & 64.1 \\
 & Yes & 26.5$\pm$0.39 & 22.1$\pm$0.27 & 22.4$\pm$0.26 & 64.6 \\
\addlinespace[0.2em]
FineWeb-Edu & No & 8.3$\pm$0.10 & 7.7$\pm$0.07 & 8.2$\pm$0.07 & 57.3 \\
 & Yes & 26.0$\pm$0.06 & 22.2$\pm$0.25 & 21.8$\pm$0.07 & 62.6 \\
\bottomrule
\end{tabular}
\end{table}

\begin{table}[t]
\centering
\caption{The front-loading effects and pre-training dataset contrasts at 16K after Tulu3 SFT, under other weightings of the suite average, whose eleven tasks weight math at 45\% and code at 27\%. Under every view each of them stays positive. Each cell is a point estimate, the difference of two scores averaged over the three decoding seeds.}
\label{tab:domain_robustness}
\footnotesize
\setlength{\tabcolsep}{3pt}
\begin{tabular}{lrrrrrrrr}
\toprule
& \multicolumn{4}{c}{\textbf{Front-loading effect}} & \multicolumn{4}{c}{\textbf{Permissive $-$ non-permissive}} \\
\cmidrule(lr){2-5}\cmidrule(lr){6-9}
\textbf{Averaging view} & MV & Comma & Nemotron & FineWeb & \makecell{MV\\vs.\\Nemotron} & \makecell{MV\\vs.\\FineWeb} & \makecell{Comma\\vs.\\Nemotron} & \makecell{Comma\\vs.\\FineWeb} \\
\midrule
Suite average (11 tasks) & $+15.1$ & $+13.5$ & $+14.0$ & $+14.6$ & $+4.6$ & $+4.4$ & $+3.2$ & $+3.0$ \\
Equal-domain average & $+11.6$ & $+10.9$ & $+12.8$ & $+13.4$ & $+2.6$ & $+3.0$ & $+2.3$ & $+2.7$ \\
Drop math domain & $+10.8$ & $+11.5$ & $+15.1$ & $+15.2$ & $+2.7$ & $+3.5$ & $+3.0$ & $+3.7$ \\
Drop code domain & $+13.5$ & $+11.2$ & $+10.3$ & $+11.0$ & $+3.6$ & $+3.0$ & $+2.1$ & $+1.5$ \\
Drop science domain & $+18.4$ & $+16.2$ & $+16.1$ & $+17.1$ & $+5.9$ & $+5.8$ & $+4.0$ & $+3.8$ \\
Drop instruction domain & $+15.9$ & $+14.3$ & $+14.3$ & $+14.8$ & $+5.2$ & $+4.8$ & $+3.5$ & $+3.1$ \\
\bottomrule
\end{tabular}
\end{table}

\subsection{Contrasts}
\label{app:stats-frontloading}

Table~\ref{tab:contrasts} gives every contrast of the study with its interval, in three
families corrected separately: the front-loading effects, the pre-training dataset contrasts at matched
enrichment, and the interaction. The intervals come from the paired item-level bootstrap of
Appendix~\ref{app:stats} with 2{,}000 replicates, with items resampled within each benchmark and
IFEval's prompts with all their instructions, and the $q$-values are Benjamini--Hochberg adjusted
within each family. Comma0.1's contrasts are in the pre-training dataset and interaction families. Except
for MixtureVitae at 4K, the front-loading effect is largest at the base and shrinks under
Phase~1 without disappearing.

It does not compare the two permissive pre-training datasets with each other. With front-loading,
Comma0.1 is ahead of MixtureVitae at every 4K stage, where MV minus Comma0.1 is
\pfl{pair.mv-comma.4k.min} to \pfl{pair.mv-comma.4k.max} points (\pfl{pair.mv-comma.4k.q}). At
16K the two cannot be told apart once these six contrasts are corrected as a family of their
own, at the base (\pfl{pair.mv-comma.16k.base} points, \pfl{pair.mv-comma.16k.base.q}) or after
SFT and DPO (\pfl{pair.mv-comma.16k.sft} and \pfl{pair.mv-comma.16k.dpo} points,
\pfl{pair.mv-comma.16k.sft.q} and \pfl{pair.mv-comma.16k.dpo.q}).

\paragraph{The language contrasts.}
Table~\ref{tab:contrasts_language} gives the same three families on the 11-task language
average. Enrichment raises the language average of MixtureVitae, Comma0.1 and FineWeb-Edu at
both context lengths, while the change for Nemotron-CC-HQ, \langci{fl.nemotron.4k.avg} points at
4K and \langci{fl.nemotron.16k.avg} at 16K, cannot be told from zero
(\langci{fl.nemotron.4k.avg.q} and \langci{fl.nemotron.16k.avg.q}). At matched front-loading, the
permissive pre-training datasets trail the non-permissive ones in all eight comparisons, by
\langci{fl.permissiveness.16k.min} to \langci{fl.permissiveness.16k.max} points at 16K (each
\langci{fl.permissiveness.16k.qmax}).

\begin{table}[t]
\centering
\caption{Contrasts of the front-loading study on the reasoning suite average, in points, with 95\% intervals and Benjamini--Hochberg $q$-values adjusted within each of the three families. Positive values favour enrichment in the first block and the permissive pre-training dataset in the second and third.}
\label{tab:contrasts}
\small
\setlength{\tabcolsep}{5pt}
\resizebox{\linewidth}{!}{%
\begin{tabular}{llrlrrlr}
\toprule
& & \multicolumn{3}{c}{\textbf{4K context}} & \multicolumn{3}{c}{\textbf{16K context}} \\
\cmidrule(lr){3-5}\cmidrule(lr){6-8}
\textbf{Contrast} & \textbf{Stage} & \textbf{Estimate} & \textbf{95\% CI} & \textbf{$q$} & \textbf{Estimate} & \textbf{95\% CI} & \textbf{$q$} \\
\midrule
\multicolumn{8}{l}{\emph{Front-loading effect, within pre-training dataset}} \\
\quad MixtureVitae & Base & $+9.78$ & $[+8.40, +11.14]$ & $<0.001$ & $+17.73$ & $[+16.08, +19.45]$ & $<0.001$ \\
\quad  & SFT & $+11.84$ & $[+10.17, +13.41]$ & $<0.001$ & $+15.09$ & $[+13.31, +16.95]$ & $<0.001$ \\
\quad  & DPO & $+12.38$ & $[+10.68, +14.15]$ & $<0.001$ & $+15.23$ & $[+13.52, +17.01]$ & $<0.001$ \\
\quad Comma0.1 & Base & $+20.08$ & $[+18.22, +22.03]$ & $<0.001$ & $+16.48$ & $[+14.81, +18.30]$ & $<0.001$ \\
\quad  & SFT & $+14.29$ & $[+12.88, +15.79]$ & $<0.001$ & $+13.55$ & $[+11.98, +15.11]$ & $<0.001$ \\
\quad  & DPO & $+15.20$ & $[+13.61, +16.92]$ & $<0.001$ & $+13.42$ & $[+11.87, +14.95]$ & $<0.001$ \\
\quad Nemotron-CC-HQ & Base & $+18.28$ & $[+16.55, +20.05]$ & $<0.001$ & $+18.68$ & $[+17.09, +20.35]$ & $<0.001$ \\
\quad  & SFT & $+14.08$ & $[+12.61, +15.51]$ & $<0.001$ & $+13.98$ & $[+12.67, +15.28]$ & $<0.001$ \\
\quad  & DPO & $+14.76$ & $[+13.37, +16.22]$ & $<0.001$ & $+14.05$ & $[+12.69, +15.43]$ & $<0.001$ \\
\quad FineWeb-Edu & Base & $+18.67$ & $[+16.89, +20.62]$ & $<0.001$ & $+17.71$ & $[+15.91, +19.50]$ & $<0.001$ \\
\quad  & SFT & $+15.04$ & $[+13.67, +16.49]$ & $<0.001$ & $+14.58$ & $[+13.21, +16.07]$ & $<0.001$ \\
\quad  & DPO & $+15.38$ & $[+13.91, +16.81]$ & $<0.001$ & $+13.58$ & $[+12.11, +15.02]$ & $<0.001$ \\
\midrule
\multicolumn{8}{l}{\emph{Permissive minus non-permissive pre-training dataset, both enriched}} \\
\quad MV $-$ Nemotron & Base & $-5.02$ & $[-6.94, -3.06]$ & $<0.001$ & $+2.58$ & $[+0.83, +4.29]$ & $0.006$ \\
\quad  & SFT & $+0.84$ & $[-0.93, +2.54]$ & $0.406$ & $+4.55$ & $[+2.83, +6.39]$ & $<0.001$ \\
\quad  & DPO & $+0.83$ & $[-0.82, +2.56]$ & $0.350$ & $+4.53$ & $[+2.55, +6.34]$ & $<0.001$ \\
\quad MV $-$ FineWeb & Base & $-7.35$ & $[-9.29, -5.49]$ & $<0.001$ & $+3.01$ & $[+1.09, +4.90]$ & $0.007$ \\
\quad  & SFT & $+0.71$ & $[-0.93, +2.28]$ & $0.407$ & $+4.38$ & $[+2.59, +6.16]$ & $<0.001$ \\
\quad  & DPO & $+1.26$ & $[-0.51, +3.15]$ & $0.223$ & $+5.11$ & $[+3.40, +6.84]$ & $<0.001$ \\
\quad Comma $-$ Nemotron & Base & $+5.36$ & $[+3.59, +7.22]$ & $<0.001$ & $+1.05$ & $[-0.73, +2.95]$ & $0.284$ \\
\quad  & SFT & $+3.50$ & $[+1.80, +5.30]$ & $<0.001$ & $+3.20$ & $[+1.74, +4.60]$ & $<0.001$ \\
\quad  & DPO & $+3.89$ & $[+2.26, +5.49]$ & $<0.001$ & $+3.00$ & $[+1.46, +4.43]$ & $<0.001$ \\
\quad Comma $-$ FineWeb & Base & $+3.03$ & $[+1.34, +4.80]$ & $0.002$ & $+1.49$ & $[-0.16, +3.20]$ & $0.102$ \\
\quad  & SFT & $+3.37$ & $[+1.68, +5.04]$ & $<0.001$ & $+3.02$ & $[+1.56, +4.49]$ & $<0.001$ \\
\quad  & DPO & $+4.32$ & $[+2.67, +6.08]$ & $<0.001$ & $+3.58$ & $[+2.21, +5.02]$ & $<0.001$ \\
\midrule
\multicolumn{8}{l}{\emph{Interaction: front-loading effect, permissive minus non-permissive}} \\
\quad MV $-$ non-permissive & Base & $-8.70$ & $[-10.54, -6.88]$ & $0.006$ & $-0.47$ & $[-2.43, +1.38]$ & $0.791$ \\
\quad  & SFT & $-2.72$ & $[-4.49, -1.03]$ & $0.009$ & $+0.81$ & $[-1.13, +2.79]$ & $0.674$ \\
\quad  & DPO & $-2.69$ & $[-4.48, -0.77]$ & $0.050$ & $+1.42$ & $[-0.65, +3.45]$ & $0.339$ \\
\quad Comma $-$ non-permissive & Base & $+1.60$ & $[-0.03, +3.33]$ & $0.148$ & $-1.72$ & $[-3.49, +0.08]$ & $0.148$ \\
\quad  & SFT & $-0.26$ & $[-1.93, +1.45]$ & $0.836$ & $-0.73$ & $[-2.35, +0.86]$ & $0.613$ \\
\quad  & DPO & $+0.13$ & $[-1.53, +1.88]$ & $0.860$ & $-0.39$ & $[-2.16, +1.24]$ & $0.791$ \\
\bottomrule
\end{tabular}}
\end{table}

\begin{table}[t]
\centering
\caption{The contrasts of Table~\ref{tab:contrasts} on the 11-task language average of the sixteen checkpoints of Table~\ref{tab:factorial_language}, the 4K pretrained bases and their 16K extended checkpoints, before Tulu3. The intervals resample the questions within each task. Averaging each question over the three seeds for selecting prompt examples moves no estimate by more than 0.38 points and no contrast across $q = 0.05$.}
\label{tab:contrasts_language}
\footnotesize
\setlength{\tabcolsep}{4pt}
\begin{tabular}{@{}lrlrrlr@{}}
\toprule
& \multicolumn{3}{c}{\textbf{4K}} & \multicolumn{3}{c}{\textbf{16K}} \\
\cmidrule(lr){2-4}\cmidrule(lr){5-7}
\textbf{Contrast} & \textbf{Estimate} & \textbf{95\% CI} & \textbf{$q$} & \textbf{Estimate} & \textbf{95\% CI} & \textbf{$q$} \\
\midrule
\multicolumn{7}{l}{\emph{Front-loading effect, within pre-training dataset}} \\
\quad MixtureVitae & $+4.78$ & $[+3.94, +5.60]$ & $<0.001$ & $+4.12$ & $[+3.26, +4.99]$ & $<0.001$ \\
\quad Comma0.1 & $+6.57$ & $[+5.76, +7.39]$ & $<0.001$ & $+4.93$ & $[+4.09, +5.75]$ & $<0.001$ \\
\quad Nemotron-CC-HQ & $+0.38$ & $[-0.42, +1.21]$ & $0.377$ & $+0.51$ & $[-0.38, +1.34]$ & $0.258$ \\
\quad FineWeb-Edu & $+6.10$ & $[+5.31, +6.84]$ & $<0.001$ & $+5.27$ & $[+4.51, +6.01]$ & $<0.001$ \\
\midrule
\multicolumn{7}{l}{\emph{Permissive minus non-permissive pre-training dataset, both enriched}} \\
\quad MV $-$ Nemotron & $-8.73$ & $[-9.65, -7.83]$ & $<0.001$ & $-9.62$ & $[-10.56, -8.65]$ & $<0.001$ \\
\quad MV $-$ FineWeb & $-7.02$ & $[-7.99, -6.05]$ & $<0.001$ & $-7.62$ & $[-8.53, -6.73]$ & $<0.001$ \\
\quad Comma $-$ Nemotron & $-7.94$ & $[-8.97, -6.93]$ & $<0.001$ & $-7.55$ & $[-8.50, -6.63]$ & $<0.001$ \\
\quad Comma $-$ FineWeb & $-6.23$ & $[-7.18, -5.26]$ & $<0.001$ & $-5.54$ & $[-6.42, -4.67]$ & $<0.001$ \\
\midrule
\multicolumn{7}{l}{\emph{Interaction: front-loading effect, permissive minus non-permissive}} \\
\quad MV $-$ non-permissive & $+1.53$ & $[+0.47, +2.50]$ & $0.010$ & $+1.22$ & $[+0.15, +2.33]$ & $0.028$ \\
\quad Comma $-$ non-permissive & $+3.33$ & $[+2.33, +4.35]$ & $0.001$ & $+2.04$ & $[+1.06, +3.09]$ & $0.001$ \\
\bottomrule
\end{tabular}
\end{table}

\FloatBarrier

\subsection{Complete results}

\begin{figure}[t]
\centering
\includegraphics[width=\linewidth]{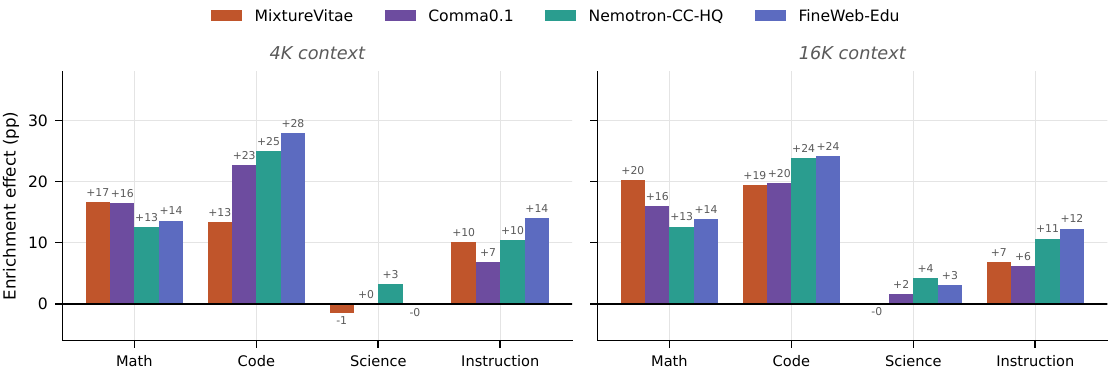}
\caption{Front-loading effect by capability domain after Tulu3 SFT. The domains are math
(AIME24, AIME25, AMC23, MATH500 and GSM8K), code (HumanEval, LiveCodeBench and MBPP),
science (GPQA-Diamond and JEEBench) and instruction following (IFEval). The gain is not
confined to mathematics, and instruction following improves in every pre-training dataset. Protocol~A.}
\label{fig:domains}
\end{figure}

Table~\ref{tab:factorial_perbenchmark} gives every benchmark of the four arms that
Table~\ref{tab:phase1_zoo_full} does not hold, and Table~\ref{tab:factorial_language} the
language suite of the \pfl{n.language.word} pretrained bases and 16K extended checkpoints.
Without front-loading, FineWeb-Edu and both permissive pre-training datasets score at chance on 5-shot
MMLU and 10-shot CommonsenseQA, and enrichment moves them above it. Nemotron-CC-HQ scores
\plang{main.nemotron.base.mmlu} on MMLU and \plang{main.nemotron.base.csqa} on CommonsenseQA
without front-loading. Figure~\ref{fig:domains} splits the front-loading effect by domain.

\begin{table}[t]
\centering
\caption{Per-benchmark results for the 300B front-loading $\times$ pre-training dataset factorial. Enriched models include the MixtureVitae instruction and reasoning subset in their pretraining mixture, and the models marked not enriched do not. Protocol~A (Appendix Table~\ref{tab:eval-settings-A}). Values are mean$\pm$SD over decoding seeds 42, 1234, and 2025. The table gives the four arms that are not models of Table~\ref{tab:phase1_zoo_full}: MixtureVitae without enrichment and the three enriched reference mixtures. The other four, the main MixtureVitae model and Comma0.1, Nemotron-CC-HQ and FineWeb-Edu without enrichment, are rows of Table~\ref{tab:phase1_zoo_full} with the same values. The table has two panels: (a) mathematics, (b) code, science and instruction following, and the suite average.}
\label{tab:factorial_perbenchmark}
\footnotesize
\setlength{\tabcolsep}{4pt}
\begin{tabular}{lrrrrr}
\toprule
\multicolumn{6}{l}{\textbf{(a) Mathematics}} \\
\midrule
\textbf{Model} & \textbf{A24} & \textbf{A25} & \textbf{AMC} & \textbf{M500} & \textbf{GSM8K} \\
\midrule
\addlinespace[0.2em]
MV (not enriched) & 0.0$\pm$0.00 & 0.0$\pm$0.00 & 0.0$\pm$0.00 & 0.1$\pm$0.12 & 3.3$\pm$0.00 \\
\quad $\to$ SFT & 0.0$\pm$0.00 & 0.0$\pm$0.00 & 2.5$\pm$0.00 & 1.9$\pm$0.12 & 4.4$\pm$0.00 \\
\quad $\to$ SFT $\to$ DPO & 0.0$\pm$0.00 & 0.0$\pm$0.00 & 2.5$\pm$0.00 & 1.7$\pm$0.23 & 4.0$\pm$0.00 \\
\midrule
\addlinespace[0.2em]
Comma0.1 (enriched) & 0.0$\pm$0.00 & 12.2$\pm$1.92 & 21.7$\pm$1.44 & 52.9$\pm$0.31 & 57.7$\pm$0.00 \\
\quad $\to$ SFT & 0.0$\pm$0.00 & 0.0$\pm$0.00 & 8.3$\pm$2.89 & 29.2$\pm$1.04 & 56.5$\pm$0.00 \\
\quad $\to$ SFT $\to$ DPO & 0.0$\pm$0.00 & 0.0$\pm$0.00 & 16.7$\pm$2.89 & 30.7$\pm$0.31 & 56.6$\pm$0.00 \\
\midrule
\addlinespace[0.2em]
Nemotron (enriched) & 1.1$\pm$1.92 & 5.6$\pm$1.92 & 25.0$\pm$0.00 & 44.6$\pm$0.69 & 52.7$\pm$0.00 \\
\quad $\to$ SFT & 0.0$\pm$0.00 & 0.0$\pm$0.00 & 7.5$\pm$0.00 & 19.4$\pm$0.40 & 50.9$\pm$0.00 \\
\quad $\to$ SFT $\to$ DPO & 1.1$\pm$1.92 & 0.0$\pm$0.00 & 7.5$\pm$2.50 & 19.9$\pm$0.99 & 51.5$\pm$0.00 \\
\midrule
\addlinespace[0.2em]
FineWeb-Edu (enriched) & 0.0$\pm$0.00 & 6.7$\pm$0.00 & 22.5$\pm$0.00 & 47.0$\pm$1.11 & 53.5$\pm$0.00 \\
\quad $\to$ SFT & 0.0$\pm$0.00 & 0.0$\pm$0.00 & 9.2$\pm$1.44 & 17.9$\pm$0.42 & 50.1$\pm$0.00 \\
\quad $\to$ SFT $\to$ DPO & 0.0$\pm$0.00 & 0.0$\pm$0.00 & 7.5$\pm$0.00 & 18.4$\pm$0.20 & 50.2$\pm$0.00 \\
\midrule
\addlinespace[0.2em]
MV-16K (not enriched) & 0.0$\pm$0.00 & 0.0$\pm$0.00 & 2.5$\pm$0.00 & 2.6$\pm$0.20 & 5.4$\pm$0.00 \\
\quad $\to$ SFT & 0.0$\pm$0.00 & 0.0$\pm$0.00 & 0.0$\pm$0.00 & 2.3$\pm$0.12 & 5.0$\pm$0.00 \\
\quad $\to$ SFT $\to$ DPO & 0.0$\pm$0.00 & 0.0$\pm$0.00 & 0.8$\pm$1.44 & 2.6$\pm$0.20 & 4.6$\pm$0.00 \\
\midrule
\addlinespace[0.2em]
Comma0.1-16K (enriched) & 1.1$\pm$1.92 & 0.0$\pm$0.00 & 23.3$\pm$2.89 & 41.8$\pm$0.00 & 59.6$\pm$0.00 \\
\quad $\to$ SFT & 0.0$\pm$0.00 & 0.0$\pm$0.00 & 10.0$\pm$0.00 & 26.7$\pm$0.31 & 55.4$\pm$0.00 \\
\quad $\to$ SFT $\to$ DPO & 0.0$\pm$0.00 & 0.0$\pm$0.00 & 9.2$\pm$1.44 & 27.7$\pm$0.12 & 55.9$\pm$0.00 \\
\midrule
\addlinespace[0.2em]
Nemotron-16K (enriched) & 0.0$\pm$0.00 & 1.1$\pm$1.92 & 20.0$\pm$2.50 & 39.9$\pm$0.50 & 59.8$\pm$0.00 \\
\quad $\to$ SFT & 0.0$\pm$0.00 & 0.0$\pm$0.00 & 6.7$\pm$1.44 & 18.5$\pm$0.46 & 49.6$\pm$0.00 \\
\quad $\to$ SFT $\to$ DPO & 0.0$\pm$0.00 & 0.0$\pm$0.00 & 5.8$\pm$1.44 & 20.3$\pm$0.50 & 50.7$\pm$0.00 \\
\midrule
\addlinespace[0.2em]
FineWeb-Edu-16K (enriched) & 0.0$\pm$0.00 & 0.0$\pm$0.00 & 13.3$\pm$1.44 & 38.0$\pm$0.35 & 57.2$\pm$0.00 \\
\quad $\to$ SFT & 0.0$\pm$0.00 & 2.2$\pm$1.92 & 5.8$\pm$1.44 & 21.9$\pm$0.64 & 51.1$\pm$0.00 \\
\quad $\to$ SFT $\to$ DPO & 0.0$\pm$0.00 & 0.0$\pm$0.00 & 2.5$\pm$0.00 & 23.1$\pm$0.31 & 51.1$\pm$0.00 \\
\bottomrule
\end{tabular}
\end{table}

\begin{table}[t]
\ContinuedFloat
\centering
\caption{(Continued) Panel (b), code, science and instruction following, and the suite average.}
\footnotesize
\setlength{\tabcolsep}{4pt}
\begin{tabular}{lrrrrrrr}
\toprule
\multicolumn{8}{l}{\textbf{(b) Code, science and instruction following, and the suite average}} \\
\midrule
\textbf{Model} & \textbf{HE} & \textbf{LCB} & \textbf{MBPP} & \textbf{GPQA} & \textbf{JEE} & \textbf{IFE} & \textbf{Avg} \\
\midrule
\addlinespace[0.2em]
MV (not enriched) & 0.0$\pm$0.00 & 0.0$\pm$0.00 & 22.0$\pm$0.20 & 23.6$\pm$0.29 & 0.0$\pm$0.00 & 30.9$\pm$0.33 & 7.3$\pm$0.03 \\
\quad $\to$ SFT & 19.1$\pm$0.35 & 1.1$\pm$0.00 & 25.1$\pm$0.50 & 25.1$\pm$0.29 & 2.3$\pm$0.30 & 37.9$\pm$0.20 & 10.9$\pm$0.02 \\
\quad $\to$ SFT $\to$ DPO & 19.7$\pm$0.35 & 1.1$\pm$0.00 & 25.4$\pm$0.00 & 25.1$\pm$0.29 & 2.5$\pm$0.53 & 41.7$\pm$0.15 & 11.2$\pm$0.08 \\
\midrule
\addlinespace[0.2em]
Comma0.1 (enriched) & 44.9$\pm$0.35 & 9.4$\pm$0.63 & 37.1$\pm$0.50 & 24.7$\pm$2.31 & 4.3$\pm$0.26 & 36.8$\pm$0.26 & 27.4$\pm$0.14 \\
\quad $\to$ SFT & 56.7$\pm$0.00 & 6.8$\pm$0.00 & 42.7$\pm$0.31 & 24.2$\pm$0.00 & 5.2$\pm$0.33 & 49.2$\pm$0.49 & 25.4$\pm$0.27 \\
\quad $\to$ SFT $\to$ DPO & 57.9$\pm$0.00 & 6.7$\pm$0.31 & 42.1$\pm$0.76 & 25.6$\pm$0.29 & 5.2$\pm$0.33 & 52.1$\pm$0.61 & 26.7$\pm$0.30 \\
\midrule
\addlinespace[0.2em]
Nemotron (enriched) & 40.2$\pm$0.61 & 7.7$\pm$0.95 & 8.7$\pm$0.12 & 20.4$\pm$1.27 & 3.3$\pm$0.42 & 33.5$\pm$0.20 & 22.1$\pm$0.22 \\
\quad $\to$ SFT & 47.8$\pm$0.70 & 2.6$\pm$0.16 & 35.1$\pm$0.12 & 24.2$\pm$0.00 & 4.3$\pm$0.15 & 48.5$\pm$0.53 & 21.9$\pm$0.13 \\
\quad $\to$ SFT $\to$ DPO & 50.0$\pm$0.00 & 3.3$\pm$0.27 & 35.5$\pm$0.23 & 26.1$\pm$0.29 & 4.8$\pm$0.78 & 51.1$\pm$0.53 & 22.8$\pm$0.25 \\
\midrule
\addlinespace[0.2em]
FineWeb-Edu (enriched) & 38.4$\pm$0.00 & 9.8$\pm$0.54 & 28.5$\pm$0.64 & 23.1$\pm$0.29 & 5.0$\pm$0.39 & 33.9$\pm$0.45 & 24.4$\pm$0.05 \\
\quad $\to$ SFT & 51.2$\pm$0.00 & 2.9$\pm$0.16 & 34.4$\pm$0.20 & 23.6$\pm$0.29 & 4.4$\pm$0.14 & 48.1$\pm$0.42 & 22.0$\pm$0.14 \\
\quad $\to$ SFT $\to$ DPO & 53.0$\pm$0.00 & 4.1$\pm$0.00 & 35.2$\pm$0.00 & 23.7$\pm$0.00 & 4.4$\pm$0.18 & 49.5$\pm$0.53 & 22.4$\pm$0.08 \\
\midrule
\addlinespace[0.2em]
MV-16K (not enriched) & 19.3$\pm$0.35 & 0.0$\pm$0.00 & 22.3$\pm$0.23 & 23.2$\pm$0.00 & 6.5$\pm$0.07 & 42.7$\pm$0.08 & 11.3$\pm$0.03 \\
\quad $\to$ SFT & 19.5$\pm$0.00 & 0.5$\pm$0.00 & 25.9$\pm$0.42 & 25.1$\pm$0.29 & 3.4$\pm$0.18 & 45.1$\pm$0.23 & 11.5$\pm$0.02 \\
\quad $\to$ SFT $\to$ DPO & 19.1$\pm$0.35 & 0.4$\pm$0.16 & 25.6$\pm$0.00 & 25.1$\pm$0.58 & 3.9$\pm$0.53 & 46.4$\pm$0.23 & 11.7$\pm$0.13 \\
\midrule
\addlinespace[0.2em]
Comma0.1-16K (enriched) & 45.3$\pm$0.35 & 2.4$\pm$0.27 & 41.4$\pm$0.20 & 24.2$\pm$0.00 & 10.8$\pm$1.26 & 52.8$\pm$0.20 & 27.5$\pm$0.34 \\
\quad $\to$ SFT & 54.3$\pm$0.00 & 6.1$\pm$0.16 & 40.8$\pm$0.40 & 24.1$\pm$0.29 & 7.2$\pm$0.83 & 53.4$\pm$0.34 & 25.3$\pm$0.13 \\
\quad $\to$ SFT $\to$ DPO & 54.9$\pm$0.61 & 6.1$\pm$0.31 & 41.8$\pm$0.20 & 23.9$\pm$0.77 & 6.5$\pm$0.51 & 53.4$\pm$0.65 & 25.4$\pm$0.27 \\
\midrule
\addlinespace[0.2em]
Nemotron-16K (enriched) & 46.5$\pm$0.35 & 6.7$\pm$0.16 & 34.7$\pm$0.12 & 27.3$\pm$0.00 & 8.3$\pm$0.83 & 46.8$\pm$0.15 & 26.5$\pm$0.39 \\
\quad $\to$ SFT & 49.8$\pm$0.35 & 0.3$\pm$0.00 & 32.5$\pm$0.23 & 25.9$\pm$0.29 & 6.0$\pm$0.29 & 53.6$\pm$0.34 & 22.1$\pm$0.27 \\
\quad $\to$ SFT $\to$ DPO & 49.4$\pm$0.61 & 0.3$\pm$0.00 & 32.9$\pm$0.12 & 24.7$\pm$0.00 & 6.8$\pm$0.50 & 55.4$\pm$0.72 & 22.4$\pm$0.26 \\
\midrule
\addlinespace[0.2em]
FineWeb-Edu-16K (enriched) & 43.9$\pm$0.00 & 8.2$\pm$0.31 & 35.3$\pm$0.12 & 29.0$\pm$0.29 & 9.1$\pm$0.97 & 52.4$\pm$0.34 & 26.0$\pm$0.06 \\
\quad $\to$ SFT & 45.5$\pm$0.35 & 2.7$\pm$0.00 & 31.7$\pm$0.23 & 26.8$\pm$0.51 & 5.4$\pm$0.30 & 51.5$\pm$0.08 & 22.2$\pm$0.25 \\
\quad $\to$ SFT $\to$ DPO & 45.1$\pm$0.61 & 2.6$\pm$0.16 & 31.4$\pm$0.00 & 25.3$\pm$0.00 & 5.1$\pm$1.05 & 53.7$\pm$0.00 & 21.8$\pm$0.07 \\
\bottomrule
\end{tabular}
\end{table}

\begin{table}[t]
\centering
\caption{Language understanding for the sixteen factorial checkpoints, on the 4K pretrained bases and their 16K extended checkpoints. This suite is scored by the LM Evaluation Harness under its own settings and is not on either reasoning protocol. Single seed. Accuracies in percent, \texttt{acc\_norm} where the harness reports it, and shot counts are in Table~\ref{tab:eval_settings_general}. Without enrichment, FineWeb-Edu and the MixtureVitae pre-training dataset sit at chance on MMLU and CommonsenseQA. Comma0.1 without enrichment reuses the Comma0.1 model of Table~\ref{tab:phase1_zoo}, and it also sits at chance on MMLU and CommonsenseQA. The enriched MixtureVitae rows reuse the main MixtureVitae model, as in Table~\ref{tab:lang_eval_table2}. Table~\ref{tab:contrasts_language} gives 95\% intervals for its contrasts.}
\label{tab:factorial_language}
\scriptsize
\setlength{\tabcolsep}{2pt}
\begin{tabular}{llrrrrrrrrrrrr}
\toprule
\textbf{Model} & \textbf{Enriched} & \textbf{MMLU} & \textbf{HellaS} & \textbf{CSQA} & \textbf{ARC-C} & \textbf{ARC-E} & \textbf{PIQA} & \textbf{BoolQ} & \textbf{WinoG} & \textbf{OBQA} & \textbf{COPA} & \textbf{LAMBADA} & \textbf{Avg} \\
\midrule
MixtureVitae & Yes & 41.9 & 54.5 & 51.4 & 40.3 & 70.9 & 70.4 & 73.5 & 57.8 & 34.2 & 71.0 & 48.1 & 55.8 \\
MixtureVitae & No & 25.8 & 52.2 & 22.4 & 38.2 & 68.8 & 70.5 & 64.8 & 58.2 & 36.4 & 73.0 & 51.2 & 51.0 \\
Comma0.1 & Yes & 40.4 & 55.4 & 52.1 & 39.8 & 69.4 & 71.2 & 75.3 & 59.5 & 36.2 & 70.0 & 53.4 & 56.6 \\
Comma0.1 & No & 26.5 & 53.5 & 20.4 & 36.2 & 63.1 & 71.2 & 63.2 & 59.3 & 32.6 & 70.0 & 54.5 & 50.0 \\
Nemotron & Yes & 50.5 & 68.9 & 62.1 & 52.3 & 80.3 & 77.6 & 79.3 & 62.9 & 38.6 & 80.0 & 57.7 & 64.6 \\
Nemotron & No & 46.4 & 71.5 & 48.6 & 52.4 & 80.9 & 78.7 & 77.4 & 65.0 & 42.0 & 85.0 & 58.0 & 64.2 \\
FineWeb-Edu & Yes & 47.5 & 65.3 & 55.7 & 49.5 & 79.9 & 76.9 & 77.3 & 62.6 & 43.0 & 79.0 & 54.6 & 62.8 \\
FineWeb-Edu & No & 26.1 & 67.1 & 21.1 & 48.5 & 76.9 & 77.1 & 64.9 & 62.4 & 42.4 & 82.0 & 55.7 & 56.7 \\
\midrule
MixtureVitae-16K & Yes & 41.1 & 53.1 & 48.8 & 41.6 & 71.4 & 69.7 & 72.6 & 57.9 & 31.8 & 67.0 & 49.4 & 55.0 \\
MixtureVitae-16K & No & 26.1 & 51.0 & 22.5 & 38.9 & 68.6 & 69.9 & 61.9 & 57.9 & 34.6 & 76.0 & 51.8 & 50.8 \\
Comma0.1-16K & Yes & 40.4 & 53.7 & 49.0 & 41.9 & 71.9 & 70.7 & 78.3 & 59.4 & 35.6 & 73.0 & 53.6 & 57.0 \\
Comma0.1-16K & No & 26.8 & 52.5 & 22.8 & 39.7 & 68.1 & 71.8 & 63.9 & 60.9 & 33.4 & 76.0 & 57.2 & 52.1 \\
Nemotron-16K & Yes & 49.5 & 67.7 & 61.7 & 52.3 & 81.4 & 77.9 & 79.5 & 62.8 & 38.2 & 81.0 & 58.5 & 64.6 \\
Nemotron-16K & No & 46.5 & 70.0 & 50.6 & 52.0 & 80.7 & 78.1 & 77.1 & 64.6 & 41.8 & 83.0 & 60.1 & 64.1 \\
FineWeb-Edu-16K & Yes & 46.4 & 62.5 & 56.4 & 50.2 & 79.6 & 76.7 & 77.6 & 62.1 & 41.8 & 79.0 & 56.1 & 62.6 \\
FineWeb-Edu-16K & No & 26.8 & 64.7 & 20.9 & 48.1 & 78.8 & 76.6 & 70.0 & 63.1 & 42.8 & 81.0 & 57.5 & 57.3 \\
\bottomrule
\end{tabular}
\end{table}

\FloatBarrier

\section{Reasoning post-training: controls and diagnostics}
\label{app:phase2}

Every change in this appendix is a checkpoint minus the checkpoint its run was trained from,
under Protocol~B. Brackets are 95\% paired bootstrap intervals over the questions, each question
scored as its mean over the three runs, and they do not include differences between training
runs. The code tasks have no per-question verdicts in the Phase~2 records and enter with the
conservative approximation of Appendix~\ref{app:stats}. Bold marks a significant increase and
italic a significant decrease after Benjamini--Hochberg correction, within the family that each
caption names. Table~\ref{tab:phase2_endpoints}
in the main text gives the endpoints of each reasoning SFT run, and Table~\ref{tab:phase2_endpoints_full}
every checkpoint before and after it, on every task and with its standard deviation.

\subsection{Main reasoning SFT comparisons}
\label{app:stats-phase2}

\begin{table}[t]
\centering
\caption{\textbf{Reasoning post-training: every checkpoint of Table~\ref{tab:phase2_endpoints}.} Before and After are the checkpoints before and after each OT3-30K SFT run, not before and after Tulu3. Starting checkpoints are evaluated again here, so these values are paired within the table and must not be compared with the Phase~1 tables. Protocol~B (Appendix Table~\ref{tab:eval-settings-B}). Values are mean$\pm$SD over three sampled runs, and Avg is the mean over the eleven tasks shown.}
\label{tab:phase2_endpoints_full}
\footnotesize
\setlength{\tabcolsep}{3pt}
\begin{tabular}{llrrrrr}
\toprule
\multicolumn{7}{l}{\textbf{(a) Mathematics}} \\
\midrule
\textbf{Model} & \textbf{Stage} & \textbf{A24} & \textbf{A25} & \textbf{AMC} & \textbf{M500} & \textbf{GSM8K} \\
\midrule
\multicolumn{7}{l}{\emph{Main comparison: Tulu3 SFT $\rightarrow$ OT3-30K}} \\
MixtureVitae & Before & 1.1$\pm$1.92 & 0.0$\pm$0.00 & 8.3$\pm$3.82 & 29.2$\pm$6.41 & 46.3$\pm$0.88 \\
 & After & 11.1$\pm$3.85 & 16.7$\pm$3.33 & 46.7$\pm$6.29 & 71.0$\pm$1.06 & 49.0$\pm$1.75 \\
Comma0.1 & Before & 0.0$\pm$0.00 & 1.1$\pm$1.92 & 2.5$\pm$2.50 & 1.7$\pm$0.61 & 11.0$\pm$0.77 \\
 & After & 0.0$\pm$0.00 & 0.0$\pm$0.00 & 0.0$\pm$0.00 & 1.3$\pm$0.58 & 13.4$\pm$0.80 \\
Nemotron-CC-HQ & Before & 0.0$\pm$0.00 & 0.0$\pm$0.00 & 2.5$\pm$2.50 & 1.5$\pm$0.83 & 6.6$\pm$0.85 \\
 & After & 0.0$\pm$0.00 & 0.0$\pm$0.00 & 1.7$\pm$2.89 & 1.5$\pm$0.23 & 6.3$\pm$0.39 \\
FineWeb-Edu & Before & 0.0$\pm$0.00 & 1.1$\pm$1.92 & 0.0$\pm$0.00 & 0.8$\pm$0.53 & 7.3$\pm$0.76 \\
 & After & 0.0$\pm$0.00 & 0.0$\pm$0.00 & 1.7$\pm$1.44 & 0.6$\pm$0.00 & 6.2$\pm$0.72 \\
SmolLM2 1.7B & Before & 0.0$\pm$0.00 & 0.0$\pm$0.00 & 1.7$\pm$2.89 & 6.7$\pm$0.70 & 25.9$\pm$1.45 \\
 & After & 0.0$\pm$0.00 & 0.0$\pm$0.00 & 1.7$\pm$1.44 & 6.6$\pm$0.92 & 23.1$\pm$1.34 \\
Qwen2.5 1.5B & Before & 0.0$\pm$0.00 & 0.0$\pm$0.00 & 6.7$\pm$1.44 & 21.0$\pm$2.78 & 55.1$\pm$0.39 \\
 & After & 4.4$\pm$5.09 & 1.1$\pm$1.92 & 26.7$\pm$7.22 & 44.9$\pm$2.00 & 57.6$\pm$0.34 \\
Qwen3 1.7B & Before & 1.1$\pm$1.92 & 0.0$\pm$0.00 & 12.5$\pm$2.50 & 24.7$\pm$2.50 & 64.7$\pm$0.80 \\
 & After & 0.0$\pm$0.00 & 0.0$\pm$0.00 & 1.7$\pm$1.44 & 10.9$\pm$0.42 & 25.7$\pm$0.38 \\
\addlinespace
\multicolumn{7}{l}{\emph{Enriched, 300B tokens}} \\
Comma0.1 & Before & 0.0$\pm$0.00 & 0.0$\pm$0.00 & 5.8$\pm$2.89 & 22.2$\pm$0.87 & 51.5$\pm$1.65 \\
 & After & 15.6$\pm$8.39 & 23.3$\pm$3.33 & 50.8$\pm$5.77 & 74.7$\pm$0.61 & 49.5$\pm$0.74 \\
Nemotron-CC-HQ & Before & 0.0$\pm$0.00 & 0.0$\pm$0.00 & 15.0$\pm$4.33 & 19.1$\pm$2.69 & 46.3$\pm$1.23 \\
 & After & 16.7$\pm$5.77 & 12.2$\pm$3.85 & 46.7$\pm$3.82 & 72.1$\pm$0.81 & 48.2$\pm$0.64 \\
FineWeb-Edu & Before & 1.1$\pm$1.92 & 0.0$\pm$0.00 & 8.3$\pm$5.77 & 17.3$\pm$3.78 & 47.1$\pm$0.52 \\
 & After & 16.7$\pm$5.77 & 18.9$\pm$1.92 & 40.8$\pm$5.77 & 69.4$\pm$0.80 & 48.0$\pm$0.66 \\
\midrule
\multicolumn{7}{l}{\emph{MixtureVitae starting point controls}} \\
16K extended & Before & 3.3$\pm$3.33 & 8.9$\pm$3.85 & 25.8$\pm$12.58 & 46.5$\pm$11.29 & 55.0$\pm$1.78 \\
 & After & 8.9$\pm$5.09 & 25.6$\pm$1.92 & 42.5$\pm$6.61 & 69.8$\pm$1.25 & 58.8$\pm$1.52 \\
Tulu3 SFT + DPO & Before & 1.1$\pm$1.92 & 1.1$\pm$1.92 & 14.2$\pm$6.29 & 30.1$\pm$3.31 & 47.4$\pm$1.20 \\
 & After & 0.0$\pm$0.00 & 4.4$\pm$1.92 & 17.5$\pm$4.33 & 34.4$\pm$1.78 & 44.4$\pm$1.52 \\
\bottomrule
\end{tabular}
\end{table}

\begin{table}[t]
\ContinuedFloat
\centering
\caption{(Continued) Panel (b), code, science and instruction following, and the suite average.}
\footnotesize
\setlength{\tabcolsep}{3pt}
\begin{tabular}{llrrrrrrr}
\toprule
\multicolumn{9}{l}{\textbf{(b) Code, science and instruction following, and the average}} \\
\midrule
\textbf{Model} & \textbf{Stage} & \textbf{HE} & \textbf{LCB} & \textbf{MBPP} & \textbf{GPQA} & \textbf{JEE} & \textbf{IFE} & \textbf{Avg} \\
\midrule
\multicolumn{9}{l}{\emph{Main comparison: Tulu3 SFT $\rightarrow$ OT3-30K}} \\
MixtureVitae & Before & 44.9$\pm$1.76 & 7.0$\pm$2.26 & 31.9$\pm$0.46 & 27.4$\pm$0.58 & 7.8$\pm$1.33 & 54.0$\pm$0.15 & 23.4$\pm$0.31 \\
 & After & 51.0$\pm$4.97 & 11.5$\pm$0.87 & 28.5$\pm$3.29 & 28.8$\pm$1.75 & 18.8$\pm$1.34 & 42.1$\pm$0.20 & 34.1$\pm$0.93 \\
Comma0.1 & Before & 14.2$\pm$0.93 & 0.4$\pm$0.31 & 16.5$\pm$2.08 & 26.4$\pm$5.40 & 5.5$\pm$0.72 & 46.8$\pm$0.52 & 11.5$\pm$0.82 \\
 & After & 1.4$\pm$0.93 & 0.0$\pm$0.00 & 0.1$\pm$0.12 & 26.8$\pm$2.81 & 2.6$\pm$0.32 & 36.8$\pm$0.08 & 7.5$\pm$0.29 \\
Nemotron-CC-HQ & Before & 2.2$\pm$1.27 & 0.0$\pm$0.00 & 1.6$\pm$0.35 & 25.3$\pm$1.34 & 2.3$\pm$0.45 & 44.7$\pm$1.69 & 7.9$\pm$0.08 \\
 & After & 0.2$\pm$0.35 & 0.0$\pm$0.00 & 0.0$\pm$0.00 & 24.2$\pm$2.62 & 3.7$\pm$0.40 & 34.7$\pm$1.40 & 6.6$\pm$0.59 \\
FineWeb-Edu & Before & 2.2$\pm$1.96 & 0.1$\pm$0.16 & 1.0$\pm$0.20 & 28.6$\pm$1.27 & 3.1$\pm$0.59 & 38.1$\pm$0.98 & 7.5$\pm$0.37 \\
 & After & 0.0$\pm$0.00 & 0.0$\pm$0.00 & 0.0$\pm$0.00 & 23.9$\pm$0.77 & 1.9$\pm$0.44 & 33.4$\pm$0.67 & 6.2$\pm$0.08 \\
SmolLM2 1.7B & Before & 23.6$\pm$2.46 & 0.9$\pm$0.31 & 23.3$\pm$0.46 & 25.1$\pm$0.77 & 8.1$\pm$1.92 & 53.8$\pm$0.72 & 15.4$\pm$0.53 \\
 & After & 14.2$\pm$3.01 & 0.2$\pm$0.31 & 10.5$\pm$0.92 & 26.3$\pm$1.01 & 3.6$\pm$0.63 & 41.7$\pm$0.72 & 11.6$\pm$0.16 \\
Qwen2.5 1.5B & Before & 46.5$\pm$0.70 & 3.1$\pm$0.31 & 39.9$\pm$1.01 & 25.9$\pm$3.58 & 6.9$\pm$2.23 & 54.9$\pm$0.47 & 23.6$\pm$0.32 \\
 & After & 21.7$\pm$6.23 & 2.8$\pm$0.68 & 12.3$\pm$1.79 & 25.9$\pm$0.77 & 14.1$\pm$0.82 & 40.6$\pm$0.98 & 22.9$\pm$0.70 \\
Qwen3 1.7B & Before & 59.8$\pm$1.22 & 3.4$\pm$0.41 & 46.5$\pm$1.86 & 28.5$\pm$2.39 & 12.7$\pm$1.00 & 59.1$\pm$1.23 & 28.5$\pm$0.95 \\
 & After & 8.5$\pm$1.06 & 0.5$\pm$0.27 & 6.7$\pm$0.76 & 29.0$\pm$2.04 & 2.0$\pm$0.47 & 38.8$\pm$0.98 & 11.3$\pm$0.31 \\
\addlinespace
\multicolumn{9}{l}{\emph{Enriched, 300B tokens}} \\
Comma0.1 & Before & 43.3$\pm$1.22 & 3.3$\pm$0.83 & 30.1$\pm$0.61 & 26.1$\pm$2.10 & 8.3$\pm$0.82 & 53.3$\pm$1.89 & 22.2$\pm$0.16 \\
 & After & 62.2$\pm$1.06 & 13.6$\pm$0.54 & 30.1$\pm$0.64 & 27.9$\pm$0.29 & 25.8$\pm$1.53 & 44.3$\pm$0.65 & 38.0$\pm$1.08 \\
Nemotron-CC-HQ & Before & 39.0$\pm$1.61 & 1.4$\pm$2.12 & 25.6$\pm$1.31 & 26.8$\pm$1.75 & 9.4$\pm$0.73 & 50.5$\pm$1.35 & 21.2$\pm$0.37 \\
 & After & 57.7$\pm$1.27 & 12.7$\pm$1.69 & 28.6$\pm$0.35 & 31.3$\pm$2.20 & 23.0$\pm$1.85 & 39.4$\pm$0.67 & 35.3$\pm$0.26 \\
FineWeb-Edu & Before & 35.8$\pm$4.58 & 2.9$\pm$1.03 & 21.8$\pm$1.97 & 26.4$\pm$0.58 & 6.8$\pm$1.19 & 52.4$\pm$1.11 & 20.0$\pm$1.22 \\
 & After & 53.5$\pm$0.93 & 11.3$\pm$1.22 & 17.1$\pm$1.01 & 30.1$\pm$3.65 & 19.1$\pm$2.47 & 41.0$\pm$0.59 & 33.3$\pm$0.95 \\
\midrule
\multicolumn{9}{l}{\emph{MixtureVitae starting point controls}} \\
16K extended & Before & 43.7$\pm$0.93 & 8.9$\pm$0.27 & 31.3$\pm$1.47 & 26.9$\pm$0.29 & 10.7$\pm$1.58 & 46.6$\pm$0.30 & 28.0$\pm$2.73 \\
 & After & 54.7$\pm$3.36 & 13.4$\pm$0.87 & 28.8$\pm$1.91 & 30.1$\pm$4.98 & 18.4$\pm$0.41 & 40.9$\pm$1.14 & 35.6$\pm$1.15 \\
Tulu3 SFT + DPO & Before & 47.2$\pm$4.74 & 6.7$\pm$2.67 & 34.6$\pm$1.06 & 27.3$\pm$0.87 & 8.2$\pm$0.75 & 54.6$\pm$1.38 & 24.8$\pm$1.13 \\
 & After & 46.1$\pm$1.41 & 8.6$\pm$1.49 & 34.5$\pm$2.44 & 27.1$\pm$1.27 & 11.5$\pm$0.51 & 49.2$\pm$0.61 & 25.3$\pm$0.80 \\
\bottomrule
\end{tabular}
\end{table}

Under the reasoning SFT on OpenThoughts3 from the Tulu3 SFT checkpoint
(Table~\ref{tab:phase2_change_intervals}), the suite average of the three matched-compute
references changes by \ptwoan{fineweb.sft-ot3.change.avg} \ptwoan{fineweb.sft-ot3.change.avg.ci}
points for FineWeb-Edu, \ptwoan{nemotron.sft-ot3.change.avg}
\ptwoan{nemotron.sft-ot3.change.avg.ci} for Nemotron-CC-HQ and \ptwoan{comma.sft-ot3.change.avg}
\ptwoan{comma.sft-ot3.change.avg.ci} for Comma0.1, and MV's by \ptwoan{mv.sft-ot3.change.avg}
\ptwoan{mv.sft-ot3.change.avg.ci}. SmolLM2 and Qwen3 decline as well, and the change of Qwen2.5,
\ptwoan{qwen25.sft-ot3.change.avg} \ptwoan{qwen25.sft-ot3.change.avg.ci}, cannot be told from
zero: it improves on MATH500, from \ptwo{qwen25.sft.m500} to \ptwo{qwen25.sft-ot3.m500}, but
loses enough elsewhere to offset that gain. From its DPO checkpoint, MV's change of \ptwoan{mv.dpo-ot3.change.avg}
\ptwoan{mv.dpo-ot3.change.avg.ci} cannot be told from zero either.

\begin{table}[t]
\centering
\caption{\textbf{Phase 2 changes on the suite average, with intervals.} The change of every run between the checkpoints of Table~\ref{tab:phase2_endpoints_full}, each against the checkpoint it was trained from: the reasoning SFT runs of Table~\ref{tab:phase2_endpoints} other than its front-loading controls, and MixtureVitae's two Tulu3 steps. Bold and italic marks are corrected over the 11 changes. The front-loading controls, with their differences of gains, are a family of their own (Appendix~\ref{app:phase2-enrichment}).}
\label{tab:phase2_change_intervals}
\small
\setlength{\tabcolsep}{4pt}
\begin{tabular}{lrr}
\toprule
\textbf{Run} & \textbf{Change, 95\% interval} & \textbf{$q$} \\
\midrule
\multicolumn{3}{l}{\emph{MixtureVitae-16K}} \\
\quad $\to$ OT3-30K (without Tulu3) & $\bm{+7.6}$ {\scriptsize$[+5.2, +10.0]$} & $<0.001$ \\
\quad $\to$ SFT & $\mathit{-4.5}$ {\scriptsize$[-6.6, -2.5]$} & $<0.001$ \\
\quad $\to$ SFT $\to$ OT3-30K & $\bm{+10.7}$ {\scriptsize$[+8.2, +13.2]$} & $<0.001$ \\
\quad $\to$ SFT $\to$ DPO & $+1.3$ {\scriptsize$[-0.5, +3.2]$} & $0.194$ \\
\quad $\to$ SFT $\to$ DPO $\to$ OT3-30K & $+0.5$ {\scriptsize$[-1.5, +2.7]$} & $0.644$ \\
\midrule
\multicolumn{3}{l}{\emph{OT3-30K from each reference's Tulu3 SFT checkpoint}} \\
\quad FineWeb-Edu-16K & $\mathit{-1.3}$ {\scriptsize$[-2.3, -0.5]$} & $0.005$ \\
\quad Nemotron-CC-HQ-16K & $\mathit{-1.3}$ {\scriptsize$[-2.0, -0.6]$} & $<0.001$ \\
\quad Comma0.1-16K & $\mathit{-4.0}$ {\scriptsize$[-5.1, -3.0]$} & $<0.001$ \\
\quad SmolLM2-16K & $\mathit{-3.8}$ {\scriptsize$[-5.1, -2.4]$} & $<0.001$ \\
\quad Qwen2.5-1.5B & $-0.7$ {\scriptsize$[-2.6, +1.3]$} & $0.536$ \\
\quad Qwen3-1.7B & $\mathit{-17.2}$ {\scriptsize$[-18.7, -15.7]$} & $<0.001$ \\
\bottomrule
\end{tabular}
\end{table}

Table~\ref{tab:phase2_endpoint_gaps} compares MV with each reference directly, on the macro
average of the five mathematics tasks and of the three contest tasks (100 problems). MV's
mathematics lead over the matched-compute references is \ptwoan{endpoint.matched.math.sft.min}
to \ptwoan{endpoint.matched.math.sft.max} points at the Tulu3 SFT checkpoints and
\ptwoan{endpoint.matched.math.ot3.min} to \ptwoan{endpoint.matched.math.ot3.max} after OT3-30K,
and its contest lead \ptwoan{endpoint.matched.contest.sft.min} to
\ptwoan{endpoint.matched.contest.sft.max} and \ptwoan{endpoint.matched.contest.ot3.min} to
\ptwoan{endpoint.matched.contest.ot3.max}, so the post-training widens both, with every interval of the
widening above zero. With each mathematics task left out in turn
(Table~\ref{tab:phase2_leave_one_out}), \ptwoan{count.loo-above-zero.phrase} remaining gaps after
OT3-30K lie above zero. On IFEval after OT3-30K, MV leads the matched-compute references by
\ptwoan{endpoint.matched.if.ot3.min} to \ptwoan{endpoint.matched.if.ot3.max} points and is level
with SmolLM2 (\ptwoan{endpoint.smollm.if.ot3} \ptwoan{endpoint.smollm.if.ot3.ci}), although its
own IFEval score falls under the post-training (Appendix~\ref{app:tradeoffs}).

\begin{table}[t]
\centering
\caption{\textbf{MixtureVitae against each reference before and after reasoning SFT.} MV minus the reference, in points, on the macro average of the five mathematics tasks (AIME24, AIME25, AMC23, MATH500, GSM8K), on the macro average of the three contest tasks (AIME24, AIME25, AMC23, 100 problems), and on IFEval, with both models at their Tulu3 SFT checkpoints and after OT3-30K from them. The widening is MV's gain under OT3-30K minus the reference's, so it says whether the gap after the post-training is larger than before it. Bold marks a significant difference in MV's favour and italic one in the reference's, corrected within each of mathematics, contest mathematics and IFEval.}
\label{tab:phase2_endpoint_gaps}
\footnotesize
\setlength{\tabcolsep}{2.5pt}
\begin{tabular}{lrrrrrr}
\toprule
 & \multicolumn{3}{c}{\textbf{Mathematics}} & \multicolumn{2}{c}{\textbf{Contest mathematics}} & \textbf{IFEval} \\ \cmidrule(lr){2-4}\cmidrule(lr){5-6}\cmidrule(lr){7-7}
\textbf{Reference} & \textbf{Tulu3 SFT} & \textbf{After OT3-30K} & \textbf{Widening} & \textbf{Tulu3 SFT} & \textbf{After OT3-30K} & \textbf{After OT3-30K} \\
\midrule
FineWeb-Edu & \makecell[r]{$\bm{+15.1}$\\{\scriptsize$[+13.7, +16.6]$}} & \makecell[r]{$\bm{+37.2}$\\{\scriptsize$[+33.3, +41.5]$}} & \makecell[r]{$\bm{+22.0}$\\{\scriptsize$[+18.2, +26.3]$}} & \makecell[r]{$\bm{+2.8}$\\{\scriptsize$[+0.6, +5.0]$}} & \makecell[r]{$\bm{+24.3}$\\{\scriptsize$[+17.5, +31.1]$}} & \makecell[r]{$\bm{+8.7}$\\{\scriptsize$[+7.0, +10.4]$}} \\
Nemotron-CC-HQ & \makecell[r]{$\bm{+14.9}$\\{\scriptsize$[+13.5, +16.3]$}} & \makecell[r]{$\bm{+37.0}$\\{\scriptsize$[+32.8, +41.1]$}} & \makecell[r]{$\bm{+22.1}$\\{\scriptsize$[+18.3, +26.5]$}} & \makecell[r]{$\bm{+2.3}$\\{\scriptsize$[+0.3, +4.5]$}} & \makecell[r]{$\bm{+24.3}$\\{\scriptsize$[+17.6, +31.1]$}} & \makecell[r]{$\bm{+7.4}$\\{\scriptsize$[+5.6, +9.2]$}} \\
Comma0.1 & \makecell[r]{$\bm{+13.7}$\\{\scriptsize$[+12.2, +15.4]$}} & \makecell[r]{$\bm{+35.9}$\\{\scriptsize$[+31.9, +40.2]$}} & \makecell[r]{$\bm{+22.2}$\\{\scriptsize$[+18.5, +26.3]$}} & \makecell[r]{$+1.9$\\{\scriptsize$[-0.3, +4.3]$}} & \makecell[r]{$\bm{+24.8}$\\{\scriptsize$[+18.1, +31.7]$}} & \makecell[r]{$\bm{+5.3}$\\{\scriptsize$[+3.8, +6.9]$}} \\
\midrule
SmolLM2 & \makecell[r]{$\bm{+10.1}$\\{\scriptsize$[+8.8, +11.6]$}} & \makecell[r]{$\bm{+32.6}$\\{\scriptsize$[+28.6, +36.8]$}} & \makecell[r]{$\bm{+22.5}$\\{\scriptsize$[+18.6, +26.7]$}} & \makecell[r]{$\bm{+2.6}$\\{\scriptsize$[+0.6, +4.8]$}} & \makecell[r]{$\bm{+24.3}$\\{\scriptsize$[+17.3, +31.3]$}} & \makecell[r]{$+0.4$\\{\scriptsize$[-2.7, +3.6]$}} \\
Qwen2.5 & \makecell[r]{$+0.4$\\{\scriptsize$[-1.1, +2.0]$}} & \makecell[r]{$\bm{+11.9}$\\{\scriptsize$[+8.7, +15.6]$}} & \makecell[r]{$\bm{+11.5}$\\{\scriptsize$[+7.6, +15.7]$}} & \makecell[r]{$+0.9$\\{\scriptsize$[-1.4, +3.1]$}} & \makecell[r]{$\bm{+14.1}$\\{\scriptsize$[+8.6, +19.8]$}} & \makecell[r]{$+1.5$\\{\scriptsize$[-0.3, +3.4]$}} \\
Qwen3 & \makecell[r]{$\mathit{-3.6}$\\{\scriptsize$[-5.2, -2.0]$}} & \makecell[r]{$\bm{+31.2}$\\{\scriptsize$[+27.3, +35.4]$}} & \makecell[r]{$\bm{+34.9}$\\{\scriptsize$[+30.5, +39.2]$}} & \makecell[r]{$-1.4$\\{\scriptsize$[-3.8, +1.1]$}} & \makecell[r]{$\bm{+24.3}$\\{\scriptsize$[+18.3, +31.0]$}} & \makecell[r]{$\bm{+3.3}$\\{\scriptsize$[+0.7, +5.9]$}} \\
\bottomrule
\end{tabular}
\end{table}

\begin{table}[t]
\centering
\caption{\textbf{The mathematics gap after OT3-30K with each task left out.} MV minus the reference after OT3-30K on the macro average of the mathematics tasks of Table~\ref{tab:phase2_endpoint_gaps}, with the task named in the column left out. The intervals are robustness diagnostics, chosen after seeing every removal, and are not corrected for multiple comparisons.}
\label{tab:phase2_leave_one_out}
\footnotesize
\setlength{\tabcolsep}{4pt}
\begin{tabular}{lrrrrr}
\toprule
\textbf{Reference} & \textbf{Without A24} & \textbf{Without A25} & \textbf{Without AMC} & \textbf{Without M500} & \textbf{Without GSM8K} \\
\midrule
FineWeb-Edu & \makecell[r]{$+43.7$\\{\scriptsize$[+39.1, +48.3]$}} & \makecell[r]{$+42.3$\\{\scriptsize$[+38.2, +46.6]$}} & \makecell[r]{$+35.2$\\{\scriptsize$[+31.8, +39.6]$}} & \makecell[r]{$+28.9$\\{\scriptsize$[+23.7, +34.2]$}} & \makecell[r]{$+35.8$\\{\scriptsize$[+30.6, +41.0]$}} \\
Nemotron-CC-HQ & \makecell[r]{$+43.5$\\{\scriptsize$[+38.9, +48.4]$}} & \makecell[r]{$+42.1$\\{\scriptsize$[+38.0, +46.3]$}} & \makecell[r]{$+35.0$\\{\scriptsize$[+31.3, +39.4]$}} & \makecell[r]{$+28.9$\\{\scriptsize$[+23.8, +34.3]$}} & \makecell[r]{$+35.6$\\{\scriptsize$[+30.4, +40.9]$}} \\
Comma0.1 & \makecell[r]{$+42.2$\\{\scriptsize$[+37.8, +46.8]$}} & \makecell[r]{$+40.8$\\{\scriptsize$[+36.8, +44.9]$}} & \makecell[r]{$+33.3$\\{\scriptsize$[+29.6, +37.6]$}} & \makecell[r]{$+27.5$\\{\scriptsize$[+22.8, +32.6]$}} & \makecell[r]{$+36.0$\\{\scriptsize$[+31.1, +41.4]$}} \\
\midrule
SmolLM2 & \makecell[r]{$+38.0$\\{\scriptsize$[+33.2, +42.8]$}} & \makecell[r]{$+36.6$\\{\scriptsize$[+32.5, +41.0]$}} & \makecell[r]{$+29.5$\\{\scriptsize$[+26.0, +33.8]$}} & \makecell[r]{$+24.7$\\{\scriptsize$[+19.8, +29.9]$}} & \makecell[r]{$+34.3$\\{\scriptsize$[+29.3, +39.7]$}} \\
Qwen2.5 & \makecell[r]{$+13.3$\\{\scriptsize$[+9.3, +17.4]$}} & \makecell[r]{$+11.0$\\{\scriptsize$[+7.7, +14.7]$}} & \makecell[r]{$+9.9$\\{\scriptsize$[+6.4, +13.6]$}} & \makecell[r]{$+8.4$\\{\scriptsize$[+4.2, +12.9]$}} & \makecell[r]{$+17.1$\\{\scriptsize$[+12.9, +21.6]$}} \\
Qwen3 & \makecell[r]{$+36.3$\\{\scriptsize$[+31.6, +40.8]$}} & \makecell[r]{$+34.9$\\{\scriptsize$[+31.0, +39.1]$}} & \makecell[r]{$+27.8$\\{\scriptsize$[+24.1, +31.7]$}} & \makecell[r]{$+24.0$\\{\scriptsize$[+19.2, +29.1]$}} & \makecell[r]{$+33.2$\\{\scriptsize$[+28.1, +38.4]$}} \\
\bottomrule
\end{tabular}
\end{table}

\subsection{Excluding the OpenThoughts3 source from pretraining}
\label{app:phase2-exclusion}

Both models of Table~\ref{tab:ot3_pretrain_ablation} are pretrained for 300B tokens and
receive the same reasoning SFT directly from their 16K extended checkpoints, rather than the
Tulu3 SFT checkpoints of the main comparison. Their starting suite averages differ by
\ptwo{noot3-gap.base.avg} points, so the exclusion is measured as the difference between their gains
(Table~\ref{tab:ot3_exclusion_gains}). With OpenThoughts3 in pretraining the suite average
gains \ptwoan{exclusion.with-ot3.avg} \ptwoan{exclusion.with-ot3.avg.ci} points, without it
\ptwoan{exclusion.without-ot3.avg} \ptwoan{exclusion.without-ot3.avg.ci}, and the difference is
\ptwoan{exclusion.difference.avg} \ptwoan{exclusion.difference.avg.ci}. On MATH500 the gains are
\ptwoan{exclusion.with-ot3.m500} and \ptwoan{exclusion.without-ot3.m500} points, a difference of
\ptwoan{exclusion.difference.m500} \ptwoan{exclusion.difference.m500.ci}.

The suite average gain without OpenThoughts3 cannot be distinguished from zero.
Without OpenThoughts3, the MATH500 gain remains positive at
\ptwoan{exclusion.without-ot3.m500} points \ptwoan{exclusion.without-ot3.m500.ci},
against \ptwoan{exclusion.with-ot3.m500} \ptwoan{exclusion.with-ot3.m500.ci} with it.
On the \povl{math500.left} MATH500 problems left after excluding the identified overlaps,
the difference between the gains is \povl{exclusion.difference.m500} points
\povl{exclusion.difference.m500.ci}. The exclusion removes the OpenThoughts3 source,
but \povl{corpus.ot3.math}\% of the mathematical question instances in the Phase~2 OT3
sample still match the remaining pretraining reasoning data (Table~\ref{tab:corpus_overlap}).
It therefore measures dependence on this source's traces and training allocation,
without separately identifying the effects of question exposure, response content or repetition.

The evaluation software samples all MATH500 questions of a run with one seed, given by the run's
number, so the answers of a run are correlated, and one run can sit far from another. For
MixtureVitae's 16K extended checkpoint the three released runs score
\ptwoan{rerun.mv.base.m500.released.run1}, \ptwoan{rerun.mv.base.m500.released.run2} and
\ptwoan{rerun.mv.base.m500.released.run3}, and the first run's answers are much shorter than the
other two runs'. An earlier single evaluation of the same checkpoint was such a first run, with
the same seed, which is why nearly all of the first run's answers are the text of that earlier
evaluation. To tell which runs are typical, the four checkpoints of the exclusion were evaluated
again on MATH500 in three runs that give each question its own seed, with the settings of the
released runs otherwise (last column of Table~\ref{tab:ot3_exclusion_gains}). MixtureVitae's 16K
extended checkpoint scores \ptwoan{rerun.mv.base.m500.min} to \ptwoan{rerun.mv.base.m500.max}
in them, a mean of \ptwoan{rerun.mv.base.m500}, close to its first released run, and each of the
other three checkpoints moves by at most \ptwoan{rerun.others.maxdiff} points from its released
mean. The MATH500 gains are then \ptwoan{exclusion.rerun.with-ot3.m500} and
\ptwoan{exclusion.rerun.without-ot3.m500} points, and their difference is
\ptwoan{exclusion.rerun.difference.m500} \ptwoan{exclusion.rerun.difference.m500.ci}, so the
released runs understate it. One such rerun of each of \ptwoan{rerun.cells.n} sampled MATH500
cells of Phase~2 lies within two standard errors of the released mean in
\ptwoan{rerun.cells.within} of them, with a median difference of \ptwoan{rerun.cells.median}
points. The reruns cover MATH500 only, so the tables report the released runs, and the suite
average is not recomputed. Panel (c) of Table~\ref{tab:phase2_domain_changes} splits the gain without
OpenThoughts3 by domain, and Table~\ref{tab:phase2_cutoff} shows how the answers of both
models end.

\begin{table}[t]
\centering
\caption{\textbf{The OT3 exclusion: the two gains and their difference.} The change of each model of Table~\ref{tab:ot3_pretrain_ablation} from its own 16K extended checkpoint under the identical OT3-30K SFT run, and the first change minus the second, which is how much more the model with OpenThoughts3 in pretraining gains. The two bases differ before reasoning SFT, so the difference of the gains is not the difference of the two endpoints. Bold and italic marks are corrected over the six results of the first two columns. The last column evaluates the four checkpoints again on MATH500, in three runs that give each question its own seed (Appendix~\ref{app:phase2-exclusion}), corrected over its three results.}
\label{tab:ot3_exclusion_gains}
\footnotesize
\setlength{\tabcolsep}{4pt}
\begin{tabular}{lrrr}
\toprule
 & \multicolumn{2}{c}{\textbf{Released runs}} & \textbf{Reruns} \\ \cmidrule(lr){2-3}\cmidrule(lr){4-4}
 & \textbf{Suite average} & \textbf{MATH500} & \textbf{MATH500} \\
\midrule
OT3 in pretraining, gain & \makecell[r]{$\bm{+7.6}$\\{\scriptsize$[+5.2, +10.0]$}} & \makecell[r]{$\bm{+23.3}$\\{\scriptsize$[+20.3, +26.0]$}} & \makecell[r]{$\bm{+32.7}$\\{\scriptsize$[+29.3, +35.8]$}} \\
OT3 removed from pretraining, gain & \makecell[r]{$+1.7$\\{\scriptsize$[-0.2, +3.6]$}} & \makecell[r]{$\bm{+8.7}$\\{\scriptsize$[+6.0, +11.6]$}} & \makecell[r]{$\bm{+8.6}$\\{\scriptsize$[+6.1, +10.9]$}} \\
\midrule
Difference of the two gains & \makecell[r]{$\bm{+5.9}$\\{\scriptsize$[+2.2, +9.9]$}} & \makecell[r]{$\bm{+14.5}$\\{\scriptsize$[+10.9, +18.4]$}} & \makecell[r]{$\bm{+24.1}$\\{\scriptsize$[+20.3, +28.0]$}} \\
\bottomrule
\end{tabular}
\end{table}

\subsection{Alternative corpora and starting checkpoints}

Table~\ref{tab:heldout_reasoning} in the main text gives the MATH500 change of every base from
its Tulu3 SFT checkpoint under each of the four reasoning datasets, without the problems the
benchmark-overlap audit identified, and Table~\ref{tab:heldout_reasoning_full} gives the same
changes on all 500 problems. Table~\ref{tab:corpus_overlap} gives how many of each 30K sample's
questions match MixtureVitae's pretraining reasoning pool. The OT3-source exclusion keeps most of
the Phase 2 OpenThoughts3 mathematics problems in other sources, with other solutions, so it
removes the source, not the questions.
\newpage

Table~\ref{tab:heldout_mv_grid} gives MixtureVitae's whole suite for the three other datasets
from each of its three starting checkpoints, with the recipe, the sample budget and the number
of epochs held fixed. The OpenThoughts3 runs from the same checkpoints are rows of
Table~\ref{tab:phase2_endpoints_full}. Superior-Reasoning gives a mixed result: it raises mathematics and lowers
code and instruction following, enough to lower the suite average from the 16K extended
checkpoint (\ptwo{mv.sr.change.avg}) but not from the SFT and DPO checkpoints
(\ptwo{mv.sft-sr.change.avg} and \ptwo{mv.dpo-sr.change.avg}).

\begin{table}[t]
\centering
\caption{\textbf{MATH500 changes on all 500 problems.} Change in MATH500 accuracy when each base's Tulu3 SFT checkpoint receives 30K samples from one of four reasoning corpora, on every problem, including those identified in the training data. Table~\ref{tab:heldout_reasoning} gives the same changes without them. Each problem is scored as its mean over three sampled runs. Brackets are 95\% paired bootstrap intervals over the same 500 problems. \textbf{Bold} marks a significant increase and \emph{italic} a significant decrease after Benjamini--Hochberg correction over the 20 changes. Protocol~B (Appendix Table~\ref{tab:eval-settings-B}).}
\label{tab:heldout_reasoning_full}
\small
\setlength{\tabcolsep}{4pt}
\resizebox{\linewidth}{!}{%
\begin{tabular}{lrrrr}
\toprule
\textbf{Base} & \textbf{OpenThoughts3} & \textbf{AceReason} & \textbf{Nemotron-Cascade} & \textbf{Superior-Reasoning} \\
\midrule
MixtureVitae & $\bm{+41.8}$ {\scriptsize$[+38.5, +45.1]$} & $\bm{+38.0}$ {\scriptsize$[+34.5, +41.4]$} & $\bm{+38.9}$ {\scriptsize$[+35.6, +42.1]$} & $\bm{+24.9}$ {\scriptsize$[+21.7, +28.2]$} \\
\midrule
Comma0.1 & $-0.3$ {\scriptsize$[-1.2, +0.5]$} & $+0.1$ {\scriptsize$[-0.7, +1.1]$} & $+0.9$ {\scriptsize$[-0.1, +2.0]$} & $+0.0$ {\scriptsize$[-0.9, +0.9]$} \\
FineWeb-Edu & $-0.2$ {\scriptsize$[-0.8, +0.5]$} & $\bm{+1.1}$ {\scriptsize$[+0.3, +1.9]$} & $+0.7$ {\scriptsize$[+0.0, +1.5]$} & $+1.0$ {\scriptsize$[+0.1, +1.9]$} \\
Nemotron-CC-HQ & $+0.0$ {\scriptsize$[-0.9, +0.9]$} & $+1.3$ {\scriptsize$[+0.1, +2.4]$} & $+1.0$ {\scriptsize$[-0.1, +2.1]$} & $+0.0$ {\scriptsize$[-0.9, +0.9]$} \\
SmolLM2 & $-0.1$ {\scriptsize$[-1.9, +1.6]$} & $\bm{+5.9}$ {\scriptsize$[+3.9, +8.1]$} & $\bm{+5.3}$ {\scriptsize$[+3.3, +7.3]$} & $\bm{+6.3}$ {\scriptsize$[+4.3, +8.3]$} \\
\bottomrule
\end{tabular}}
\end{table}

\begin{table}[t]
\centering
\caption{\textbf{The Phase 2 samples' questions in MixtureVitae's reasoning pool.} Percent of the questions of each 30K sample trained on that match a document of MixtureVitae's pretraining reasoning data other than OpenThoughts3, overall and by domain (13-gram and exact matching, Appendix~\ref{app:decontam}). Other is general questions for Nemotron-Cascade and instruction following for Superior-Reasoning. The model pretrained without the OpenThoughts3 source keeps this data, so the OT3-source exclusion keeps most of the Phase 2 OpenThoughts3 mathematics problems, with other solutions. A match is a document of the pool, not evidence that a 300B-token run drew it.}
\label{tab:corpus_overlap}
\footnotesize
\setlength{\tabcolsep}{4pt}
\begin{tabular}{lrrrrrr}
\toprule
Corpus & Questions & All & Math & Code & Science & Other \\
\midrule
OpenThoughts3 & 30{,}000 & 80.6 & 97.8 & 51.0 & 5.8 & -- \\
AceReason & 30{,}000 & 66.4 & 65.8 & 67.7 & -- & -- \\
Nemotron-Cascade & 30{,}000 & 51.0 & 65.9 & 68.0 & 12.5 & 8.2 \\
Superior-Reasoning & 30{,}000 & 46.0 & 37.8 & 97.1 & 41.4 & 0.3 \\
\bottomrule
\end{tabular}
\end{table}

\begin{table}[t]
\centering
\caption{The three other reasoning corpora from each of MixtureVitae's three starting checkpoints, with recipe, sample budget and epoch count held fixed, so that only the reasoning corpus changes. The change in parentheses is against the corresponding starting checkpoint in Table~\ref{tab:phase2_endpoints_full}, which also gives their reasoning SFT runs on OpenThoughts3. Protocol~B (Appendix Table~\ref{tab:eval-settings-B}). Values are mean$\pm$SD over three sampled runs, and Avg is the mean over the eleven tasks shown.}
\label{tab:heldout_mv_grid}
\footnotesize
\setlength{\tabcolsep}{3pt}
\begin{tabular}{lrrrrr}
\toprule
\multicolumn{6}{l}{\textbf{(a) Mathematics}} \\
\midrule
\textbf{Reasoning corpus} & \textbf{A24} & \textbf{A25} & \textbf{AMC} & \textbf{M500} & \textbf{GSM8K} \\
\midrule
\multicolumn{6}{l}{\emph{Starting from the 16K extended checkpoint}} \\
\quad AceReason & 6.7$\pm$6.67 & 13.3$\pm$0.00 & 45.0$\pm$2.50 & 68.0$\pm$1.71 & 59.7$\pm$0.65 \\
\quad Nemotron-Cascade & 11.1$\pm$8.39 & 14.4$\pm$1.92 & 44.2$\pm$1.44 & 67.0$\pm$1.11 & 59.9$\pm$0.31 \\
\quad Superior-Reasoning & 4.4$\pm$1.92 & 6.7$\pm$0.00 & 32.5$\pm$2.50 & 51.4$\pm$0.53 & 63.0$\pm$0.74 \\
\midrule
\multicolumn{6}{l}{\emph{Starting from the Tulu3 SFT checkpoint}} \\
\quad AceReason & 10.0$\pm$0.00 & 15.6$\pm$1.92 & 45.0$\pm$4.33 & 67.2$\pm$0.60 & 57.2$\pm$0.62 \\
\quad Nemotron-Cascade & 11.1$\pm$1.92 & 16.7$\pm$3.33 & 44.2$\pm$1.44 & 68.1$\pm$0.81 & 72.0$\pm$0.18 \\
\quad Superior-Reasoning & 4.4$\pm$1.92 & 7.8$\pm$5.09 & 28.3$\pm$5.20 & 54.1$\pm$1.30 & 57.8$\pm$0.55 \\
\midrule
\multicolumn{6}{l}{\emph{Starting from the Tulu3 SFT + DPO checkpoint}} \\
\quad AceReason & 12.2$\pm$1.92 & 16.7$\pm$0.00 & 40.8$\pm$6.29 & 67.1$\pm$1.33 & 57.3$\pm$0.26 \\
\quad Nemotron-Cascade & 7.8$\pm$1.92 & 18.9$\pm$1.92 & 43.3$\pm$7.64 & 68.7$\pm$1.51 & 71.8$\pm$0.36 \\
\quad Superior-Reasoning & 6.7$\pm$3.33 & 6.7$\pm$0.00 & 29.2$\pm$3.82 & 53.5$\pm$1.81 & 57.6$\pm$0.38 \\
\bottomrule
\end{tabular}
\par\medskip
\begin{tabular}{lrrrrrrr}
\toprule
\multicolumn{8}{l}{\textbf{(b) Code, science and instruction following, and the average}} \\
\midrule
\textbf{Reasoning corpus} & \textbf{HE} & \textbf{LCB} & \textbf{MBPP} & \textbf{GPQA} & \textbf{JEE} & \textbf{IFE} & \textbf{Avg} \\
\midrule
\multicolumn{8}{l}{\emph{Starting from the 16K extended checkpoint}} \\
\quad AceReason & 58.3$\pm$0.70 & 13.8$\pm$0.27 & 37.5$\pm$1.89 & 29.8$\pm$3.15 & 20.6$\pm$0.88 & 40.2$\pm$1.24 & 35.7$\pm$0.72~{\scriptsize($+7.7$)} \\
\quad Nemotron-Cascade & 54.7$\pm$2.82 & 12.6$\pm$0.78 & 37.7$\pm$1.63 & 28.6$\pm$1.27 & 20.6$\pm$0.60 & 43.1$\pm$0.87 & 35.8$\pm$0.68~{\scriptsize($+7.8$)} \\
\quad Superior-Reasoning & 31.5$\pm$5.67 & 8.6$\pm$0.41 & 20.6$\pm$1.06 & 25.9$\pm$1.62 & 10.4$\pm$1.03 & 41.6$\pm$0.61 & 27.0$\pm$0.34~{\scriptsize($-1.0$)} \\
\midrule
\multicolumn{8}{l}{\emph{Starting from the Tulu3 SFT checkpoint}} \\
\quad AceReason & 54.7$\pm$1.41 & 14.2$\pm$1.10 & 36.1$\pm$0.99 & 26.1$\pm$1.17 & 20.9$\pm$1.05 & 41.6$\pm$0.34 & 35.3$\pm$0.47~{\scriptsize($+11.9$)} \\
\quad Nemotron-Cascade & 55.1$\pm$0.93 & 13.6$\pm$1.76 & 37.2$\pm$1.59 & 28.1$\pm$0.58 & 20.9$\pm$1.14 & 44.1$\pm$0.98 & 37.4$\pm$0.34~{\scriptsize($+13.9$)} \\
\quad Superior-Reasoning & 29.5$\pm$1.86 & 7.8$\pm$0.56 & 21.8$\pm$0.35 & 25.3$\pm$2.31 & 10.2$\pm$1.06 & 41.2$\pm$0.61 & 26.2$\pm$0.48~{\scriptsize($+2.7$)} \\
\midrule
\multicolumn{8}{l}{\emph{Starting from the Tulu3 SFT + DPO checkpoint}} \\
\quad AceReason & 52.8$\pm$7.74 & 14.8$\pm$0.87 & 36.7$\pm$0.50 & 29.0$\pm$2.59 & 20.7$\pm$0.86 & 42.1$\pm$1.66 & 35.5$\pm$0.71~{\scriptsize($+10.7$)} \\
\quad Nemotron-Cascade & 52.8$\pm$4.06 & 14.4$\pm$0.72 & 37.7$\pm$1.62 & 28.6$\pm$0.77 & 22.2$\pm$0.44 & 43.9$\pm$1.43 & 37.3$\pm$1.03~{\scriptsize($+12.5$)} \\
\quad Superior-Reasoning & 29.7$\pm$1.41 & 6.2$\pm$0.00 & 22.9$\pm$1.33 & 24.6$\pm$2.28 & 10.1$\pm$1.77 & 41.2$\pm$0.15 & 26.2$\pm$1.18~{\scriptsize($+1.4$)} \\
\bottomrule
\end{tabular}
\end{table}

\FloatBarrier

\subsection{Capability trade-offs}
\label{app:tradeoffs}

\begin{table}[t]
\centering
\caption{\textbf{Phase 2 changes by domain.} Every run of Tables~\ref{tab:phase2_endpoints_full}, \ref{tab:ot3_pretrain_ablation}, \ref{tab:heldout_reasoning} and \ref{tab:heldout_mv_grid} other than the front-loading controls of Appendix~\ref{app:phase2-enrichment}, against the checkpoint it was trained from, on the mean of each domain's tasks (Table~\ref{tab:eval-settings-A} gives each task's domain) and of every task but mathematics, in three panels. Brackets are 95\% intervals. Bold and italic marks are corrected within each column, over all three panels. A dash marks a domain with a task that the run or its parent was not evaluated on.}
\label{tab:phase2_domain_changes}
\scriptsize
\setlength{\tabcolsep}{2pt}
\renewcommand{\arraystretch}{0.8}
\begin{tabular}{lrrrrr}
\toprule
\multicolumn{6}{l}{\textbf{(a) Every base from its Tulu3 SFT checkpoint}} \\
\midrule
\textbf{Training stage} & \textbf{Math} & \textbf{Code} & \textbf{Sci.\ and QA} & \textbf{IFEval} & \textbf{All but math} \\
\midrule
\multicolumn{6}{l}{\emph{MixtureVitae-16K}} \\
\quad OpenThoughts3 & \makecell[r]{$\bm{+21.9}$\\{\scriptsize$[+18.0, +26.2]$}} & \makecell[r]{$+2.4$\\{\scriptsize$[-3.8, +8.6]$}} & \makecell[r]{$\bm{+6.2}$\\{\scriptsize$[+2.2, +10.0]$}} & \makecell[r]{$\mathit{-11.9}$\\{\scriptsize$[-16.1, -8.1]$}} & \makecell[r]{$+1.3$\\{\scriptsize$[-2.2, +4.5]$}} \\
\quad AceReason & \makecell[r]{$\bm{+22.0}$\\{\scriptsize$[+18.1, +26.0]$}} & \makecell[r]{$+7.1$\\{\scriptsize$[+0.6, +13.0]$}} & \makecell[r]{$\bm{+5.9}$\\{\scriptsize$[+1.9, +9.8]$}} & \makecell[r]{$\mathit{-12.4}$\\{\scriptsize$[-16.3, -8.4]$}} & \makecell[r]{$+3.4$\\{\scriptsize$[+0.0, +6.8]$}} \\
\quad Nemotron-Cascade & \makecell[r]{$\bm{+25.4}$\\{\scriptsize$[+21.5, +29.7]$}} & \makecell[r]{$\bm{+7.4}$\\{\scriptsize$[+1.3, +13.5]$}} & \makecell[r]{$\bm{+6.9}$\\{\scriptsize$[+3.0, +10.7]$}} & \makecell[r]{$\mathit{-9.9}$\\{\scriptsize$[-13.6, -6.2]$}} & \makecell[r]{$\bm{+4.4}$\\{\scriptsize$[+0.8, +7.6]$}} \\
\quad Superior-Reasoning & \makecell[r]{$\bm{+13.5}$\\{\scriptsize$[+10.9, +16.7]$}} & \makecell[r]{$\mathit{-8.2}$\\{\scriptsize$[-13.9, -2.5]$}} & \makecell[r]{$+0.1$\\{\scriptsize$[-4.0, +4.3]$}} & \makecell[r]{$\mathit{-12.8}$\\{\scriptsize$[-16.9, -8.5]$}} & \makecell[r]{$\mathit{-6.2}$\\{\scriptsize$[-9.3, -2.9]$}} \\
\midrule
\multicolumn{6}{l}{\emph{FineWeb-Edu-16K}} \\
\quad OpenThoughts3 & \makecell[r]{$-0.1$\\{\scriptsize$[-0.8, +0.5]$}} & \makecell[r]{$\mathit{-1.1}$\\{\scriptsize$[-1.9, -0.3]$}} & \makecell[r]{$-3.0$\\{\scriptsize$[-7.2, +1.2]$}} & \makecell[r]{$\mathit{-4.7}$\\{\scriptsize$[-8.1, -1.3]$}} & \makecell[r]{$\mathit{-2.3}$\\{\scriptsize$[-4.0, -0.9]$}} \\
\quad AceReason & \makecell[r]{$-0.1$\\{\scriptsize$[-0.7, +0.3]$}} & \makecell[r]{$-0.6$\\{\scriptsize$[-2.0, +0.9]$}} & \makecell[r]{$-0.5$\\{\scriptsize$[-3.8, +2.8]$}} & \makecell[r]{$\mathit{-5.2}$\\{\scriptsize$[-8.5, -2.1]$}} & \makecell[r]{$-1.3$\\{\scriptsize$[-2.9, +0.1]$}} \\
\quad Nemotron-Cascade & \makecell[r]{$+0.1$\\{\scriptsize$[-0.7, +0.9]$}} & \makecell[r]{$-0.8$\\{\scriptsize$[-2.1, +0.4]$}} & \makecell[r]{$+0.5$\\{\scriptsize$[-3.4, +4.3]$}} & \makecell[r]{$\mathit{-4.0}$\\{\scriptsize$[-7.2, -0.9]$}} & \makecell[r]{$-0.9$\\{\scriptsize$[-2.5, +0.6]$}} \\
\quad Superior-Reasoning & \makecell[r]{$-0.5$\\{\scriptsize$[-1.1, +0.0]$}} & \makecell[r]{$\mathit{-1.1}$\\{\scriptsize$[-1.9, -0.2]$}} & \makecell[r]{$-2.1$\\{\scriptsize$[-5.7, +1.7]$}} & \makecell[r]{$+0.9$\\{\scriptsize$[-2.3, +4.5]$}} & \makecell[r]{$-1.1$\\{\scriptsize$[-2.5, +0.3]$}} \\
\midrule
\multicolumn{6}{l}{\emph{Nemotron-CC-HQ-16K}} \\
\quad OpenThoughts3 & \makecell[r]{$-0.2$\\{\scriptsize$[-0.9, +0.4]$}} & \makecell[r]{$\mathit{-1.2}$\\{\scriptsize$[-2.2, -0.2]$}} & \makecell[r]{$+0.2$\\{\scriptsize$[-2.3, +2.8]$}} & \makecell[r]{$\mathit{-10.0}$\\{\scriptsize$[-13.5, -6.5]$}} & \makecell[r]{$\mathit{-2.2}$\\{\scriptsize$[-3.4, -1.1]$}} \\
\quad AceReason & \makecell[r]{$+0.0$\\{\scriptsize$[-0.9, +0.8]$}} & \makecell[r]{$-0.5$\\{\scriptsize$[-2.1, +1.1]$}} & \makecell[r]{$+2.1$\\{\scriptsize$[-0.5, +4.8]$}} & \makecell[r]{$\mathit{-10.8}$\\{\scriptsize$[-14.0, -7.5]$}} & \makecell[r]{$-1.4$\\{\scriptsize$[-2.7, -0.1]$}} \\
\quad Nemotron-Cascade & \makecell[r]{$+0.2$\\{\scriptsize$[-0.7, +1.1]$}} & \makecell[r]{$-0.7$\\{\scriptsize$[-2.1, +0.9]$}} & \makecell[r]{$\bm{+3.8}$\\{\scriptsize$[+1.1, +6.2]$}} & \makecell[r]{$\mathit{-8.2}$\\{\scriptsize$[-11.5, -4.9]$}} & \makecell[r]{$-0.4$\\{\scriptsize$[-1.7, +0.8]$}} \\
\quad Superior-Reasoning & \makecell[r]{$-0.1$\\{\scriptsize$[-0.7, +0.6]$}} & \makecell[r]{$-1.1$\\{\scriptsize$[-2.3, +0.2]$}} & \makecell[r]{$-0.7$\\{\scriptsize$[-3.2, +2.0]$}} & \makecell[r]{$\mathit{-4.5}$\\{\scriptsize$[-7.9, -1.1]$}} & \makecell[r]{$\mathit{-1.5}$\\{\scriptsize$[-2.8, -0.2]$}} \\
\midrule
\multicolumn{6}{l}{\emph{Comma0.1-16K}} \\
\quad OpenThoughts3 & \makecell[r]{$-0.3$\\{\scriptsize$[-1.2, +0.4]$}} & \makecell[r]{$\mathit{-9.9}$\\{\scriptsize$[-12.6, -7.2]$}} & \makecell[r]{$-1.3$\\{\scriptsize$[-4.4, +1.9]$}} & \makecell[r]{$\mathit{-10.1}$\\{\scriptsize$[-13.5, -6.6]$}} & \makecell[r]{$\mathit{-7.0}$\\{\scriptsize$[-8.8, -5.2]$}} \\
\quad AceReason & \makecell[r]{$-0.4$\\{\scriptsize$[-1.2, +0.4]$}} & \makecell[r]{$\mathit{-6.7}$\\{\scriptsize$[-10.3, -3.2]$}} & \makecell[r]{$-0.6$\\{\scriptsize$[-3.4, +2.2]$}} & \makecell[r]{$\mathit{-11.5}$\\{\scriptsize$[-14.9, -8.0]$}} & \makecell[r]{$\mathit{-5.5}$\\{\scriptsize$[-7.6, -3.5]$}} \\
\quad Nemotron-Cascade & \makecell[r]{$+0.0$\\{\scriptsize$[-0.9, +0.8]$}} & \makecell[r]{$\mathit{-5.4}$\\{\scriptsize$[-9.2, -1.8]$}} & \makecell[r]{$+0.9$\\{\scriptsize$[-2.1, +3.8]$}} & \makecell[r]{$\mathit{-7.8}$\\{\scriptsize$[-11.1, -4.4]$}} & \makecell[r]{$\mathit{-3.7}$\\{\scriptsize$[-5.8, -1.4]$}} \\
\quad Superior-Reasoning & \makecell[r]{$-0.5$\\{\scriptsize$[-1.3, +0.2]$}} & \makecell[r]{$\mathit{-9.1}$\\{\scriptsize$[-12.0, -6.2]$}} & \makecell[r]{$-2.0$\\{\scriptsize$[-4.8, +0.9]$}} & \makecell[r]{$\mathit{-6.2}$\\{\scriptsize$[-9.9, -2.8]$}} & \makecell[r]{$\mathit{-6.3}$\\{\scriptsize$[-8.1, -4.5]$}} \\
\midrule
\multicolumn{6}{l}{\emph{SmolLM2-16K}} \\
\quad OpenThoughts3 & \makecell[r]{$-0.6$\\{\scriptsize$[-1.3, +0.1]$}} & \makecell[r]{$\mathit{-7.6}$\\{\scriptsize$[-12.1, -3.0]$}} & \makecell[r]{$-1.7$\\{\scriptsize$[-3.3, +0.0]$}} & \makecell[r]{$\mathit{-12.2}$\\{\scriptsize$[-14.9, -9.6]$}} & \makecell[r]{$\mathit{-6.4}$\\{\scriptsize$[-8.8, -4.0]$}} \\
\quad AceReason & -- & \makecell[r]{$-2.1$\\{\scriptsize$[-6.9, +2.8]$}} & \makecell[r]{$+1.1$\\{\scriptsize$[-1.0, +3.3]$}} & \makecell[r]{$\mathit{-7.2}$\\{\scriptsize$[-9.7, -4.6]$}} & \makecell[r]{$-1.9$\\{\scriptsize$[-4.6, +0.8]$}} \\
\quad Nemotron-Cascade & \makecell[r]{$\bm{+3.5}$\\{\scriptsize$[+2.4, +4.5]$}} & \makecell[r]{$+1.9$\\{\scriptsize$[-3.2, +6.8]$}} & \makecell[r]{$-0.4$\\{\scriptsize$[-3.6, +2.5]$}} & \makecell[r]{$\mathit{-11.4}$\\{\scriptsize$[-14.7, -8.3]$}} & \makecell[r]{$-1.1$\\{\scriptsize$[-3.9, +1.7]$}} \\
\quad Superior-Reasoning & \makecell[r]{$\bm{+3.1}$\\{\scriptsize$[+2.2, +3.9]$}} & \makecell[r]{$\mathit{-8.7}$\\{\scriptsize$[-13.0, -4.2]$}} & \makecell[r]{$-0.3$\\{\scriptsize$[-2.3, +1.7]$}} & \makecell[r]{$\mathit{-12.5}$\\{\scriptsize$[-15.8, -9.4]$}} & \makecell[r]{$\mathit{-6.5}$\\{\scriptsize$[-9.0, -4.1]$}} \\
\midrule
\multicolumn{6}{l}{\emph{Qwen2.5-1.5B}} \\
\quad OpenThoughts3 & \makecell[r]{$\bm{+10.4}$\\{\scriptsize$[+8.1, +13.0]$}} & \makecell[r]{$\mathit{-17.6}$\\{\scriptsize$[-22.8, -12.1]$}} & \makecell[r]{$\bm{+3.6}$\\{\scriptsize$[+1.1, +6.1]$}} & \makecell[r]{$\mathit{-14.3}$\\{\scriptsize$[-17.8, -10.7]$}} & \makecell[r]{$\mathit{-9.9}$\\{\scriptsize$[-12.8, -7.1]$}} \\
\midrule
\multicolumn{6}{l}{\emph{Qwen3-1.7B}} \\
\quad OpenThoughts3 & \makecell[r]{$\mathit{-13.0}$\\{\scriptsize$[-14.5, -11.5]$}} & \makecell[r]{$\mathit{-31.3}$\\{\scriptsize$[-35.6, -26.9]$}} & \makecell[r]{$\mathit{-5.1}$\\{\scriptsize$[-7.8, -2.3]$}} & \makecell[r]{$\mathit{-20.3}$\\{\scriptsize$[-23.6, -17.1]$}} & \makecell[r]{$\mathit{-20.7}$\\{\scriptsize$[-23.2, -18.1]$}} \\
\bottomrule
\end{tabular}
\end{table}

\begin{table}[t]
\ContinuedFloat
\centering
\caption{(Continued) Panels (b) and (c).}
\scriptsize
\setlength{\tabcolsep}{2pt}
\renewcommand{\arraystretch}{0.8}
\begin{tabular}{lrrrrr}
\toprule
\multicolumn{6}{l}{\textbf{(b) MixtureVitae from its 16K extended checkpoint and its DPO checkpoint}} \\
\midrule
\textbf{Training stage} & \textbf{Math} & \textbf{Code} & \textbf{Sci.\ and QA} & \textbf{IFEval} & \textbf{All but math} \\
\midrule
\multicolumn{6}{l}{\emph{MixtureVitae-16K, from its 16K extended checkpoint}} \\
\quad OpenThoughts3 & \makecell[r]{$\bm{+13.2}$\\{\scriptsize$[+9.8, +16.7]$}} & \makecell[r]{$+4.3$\\{\scriptsize$[-1.7, +10.6]$}} & \makecell[r]{$\bm{+5.4}$\\{\scriptsize$[+1.4, +9.3]$}} & \makecell[r]{$\mathit{-5.7}$\\{\scriptsize$[-8.8, -2.9]$}} & \makecell[r]{$+3.0$\\{\scriptsize$[-0.4, +6.6]$}} \\
\quad AceReason & \makecell[r]{$\bm{+10.6}$\\{\scriptsize$[+8.2, +13.1]$}} & \makecell[r]{$\bm{+8.5}$\\{\scriptsize$[+2.4, +14.7]$}} & \makecell[r]{$\bm{+6.4}$\\{\scriptsize$[+2.6, +10.2]$}} & \makecell[r]{$\mathit{-6.4}$\\{\scriptsize$[-9.3, -3.6]$}} & \makecell[r]{$\bm{+5.3}$\\{\scriptsize$[+1.9, +8.7]$}} \\
\quad Nemotron-Cascade & \makecell[r]{$\bm{+11.4}$\\{\scriptsize$[+8.7, +14.3]$}} & \makecell[r]{$\bm{+7.0}$\\{\scriptsize$[+1.2, +13.2]$}} & \makecell[r]{$\bm{+5.8}$\\{\scriptsize$[+1.9, +9.8]$}} & \makecell[r]{$\mathit{-3.5}$\\{\scriptsize$[-6.2, -0.7]$}} & \makecell[r]{$\bm{+4.9}$\\{\scriptsize$[+1.4, +8.2]$}} \\
\quad Superior-Reasoning & \makecell[r]{$\bm{+3.7}$\\{\scriptsize$[+1.1, +6.1]$}} & \makecell[r]{$\mathit{-7.8}$\\{\scriptsize$[-13.7, -1.7]$}} & \makecell[r]{$-0.6$\\{\scriptsize$[-4.9, +3.7]$}} & \makecell[r]{$\mathit{-5.0}$\\{\scriptsize$[-7.9, -2.2]$}} & \makecell[r]{$\mathit{-4.9}$\\{\scriptsize$[-8.2, -1.5]$}} \\
\midrule
\multicolumn{6}{l}{\emph{MixtureVitae-16K, from its Tulu3 SFT + DPO checkpoint}} \\
\quad OpenThoughts3 & \makecell[r]{$+1.4$\\{\scriptsize$[-0.8, +3.8]$}} & \makecell[r]{$+0.3$\\{\scriptsize$[-5.7, +6.4]$}} & \makecell[r]{$+1.6$\\{\scriptsize$[-0.5, +3.6]$}} & \makecell[r]{$\mathit{-5.3}$\\{\scriptsize$[-7.9, -2.9]$}} & \makecell[r]{$-0.2$\\{\scriptsize$[-3.3, +3.0]$}} \\
\quad AceReason & \makecell[r]{$\bm{+20.0}$\\{\scriptsize$[+16.1, +24.3]$}} & \makecell[r]{$+5.3$\\{\scriptsize$[-0.9, +11.3]$}} & \makecell[r]{$\bm{+7.1}$\\{\scriptsize$[+3.2, +11.0]$}} & \makecell[r]{$\mathit{-12.5}$\\{\scriptsize$[-16.1, -9.0]$}} & \makecell[r]{$+2.9$\\{\scriptsize$[-0.5, +6.3]$}} \\
\quad Nemotron-Cascade & \makecell[r]{$\bm{+23.3}$\\{\scriptsize$[+19.6, +27.3]$}} & \makecell[r]{$+5.5$\\{\scriptsize$[-0.5, +11.8]$}} & \makecell[r]{$\bm{+7.7}$\\{\scriptsize$[+3.7, +11.4]$}} & \makecell[r]{$\mathit{-10.7}$\\{\scriptsize$[-14.1, -7.5]$}} & \makecell[r]{$+3.5$\\{\scriptsize$[+0.1, +6.8]$}} \\
\quad Superior-Reasoning & \makecell[r]{$\bm{+11.9}$\\{\scriptsize$[+9.4, +14.8]$}} & \makecell[r]{$\mathit{-9.9}$\\{\scriptsize$[-15.5, -4.2]$}} & \makecell[r]{$-0.4$\\{\scriptsize$[-4.4, +3.6]$}} & \makecell[r]{$\mathit{-13.4}$\\{\scriptsize$[-17.4, -9.6]$}} & \makecell[r]{$\mathit{-7.3}$\\{\scriptsize$[-10.6, -3.9]$}} \\
\bottomrule
\end{tabular}
\par\medskip
\begin{tabular}{lrrrrr}
\toprule
\multicolumn{6}{l}{\textbf{(c) Controls: the Tulu3 steps, and MixtureVitae without OpenThoughts3}} \\
\midrule
\textbf{Training stage} & \textbf{Math} & \textbf{Code} & \textbf{Sci.\ and QA} & \textbf{IFEval} & \textbf{All but math} \\
\midrule
\multicolumn{6}{l}{\emph{MixtureVitae-16K, from its 16K extended checkpoint}} \\
\quad Tulu3 SFT & \makecell[r]{$\mathit{-10.9}$\\{\scriptsize$[-13.7, -8.2]$}} & \makecell[r]{$-0.1$\\{\scriptsize$[-6.1, +6.1]$}} & \makecell[r]{$-1.2$\\{\scriptsize$[-3.4, +1.0]$}} & \makecell[r]{$\bm{+7.4}$\\{\scriptsize$[+4.3, +10.6]$}} & \makecell[r]{$+0.8$\\{\scriptsize$[-2.2, +3.9]$}} \\
\midrule
\multicolumn{6}{l}{\emph{MixtureVitae-16K, from its Tulu3 SFT checkpoint}} \\
\quad Tulu3 DPO & \makecell[r]{$\bm{+1.8}$\\{\scriptsize$[+0.2, +3.4]$}} & \makecell[r]{$+1.6$\\{\scriptsize$[-4.4, +7.4]$}} & \makecell[r]{$+0.1$\\{\scriptsize$[-0.7, +0.9]$}} & \makecell[r]{$+0.6$\\{\scriptsize$[-1.9, +3.2]$}} & \makecell[r]{$+0.9$\\{\scriptsize$[-2.2, +3.9]$}} \\
\midrule
\multicolumn{6}{l}{\emph{OT3-excluded MixtureVitae-16K, from its 16K extended checkpoint}} \\
\quad OpenThoughts3 & \makecell[r]{$\bm{+3.5}$\\{\scriptsize$[+1.8, +5.6]$}} & \makecell[r]{$+1.0$\\{\scriptsize$[-5.2, +6.9]$}} & \makecell[r]{$+0.6$\\{\scriptsize$[-1.1, +2.3]$}} & \makecell[r]{$\mathit{-3.3}$\\{\scriptsize$[-5.3, -1.2]$}} & \makecell[r]{$+0.2$\\{\scriptsize$[-2.9, +3.2]$}} \\
\bottomrule
\end{tabular}
\end{table}

Table~\ref{tab:phase2_domain_changes} splits each change by domain. From the Tulu3 SFT
checkpoint, OpenThoughts3 raises MV's mathematics average by \ptwoan{mv.sft-ot3.change.math}
points and changes its IFEval score by \ptwoan{mv.sft-ot3.change.if}, and the three other
reasoning datasets move both in the same directions, so MV's gain comes mostly from mathematics
and outweighs a loss in instruction following. IFEval falls significantly under
\ptwoan{count.if-declines} of the \ptwoan{count.reasoning-runs} reasoning SFT runs in the table.
From the DPO checkpoint, OpenThoughts3 lowers IFEval by less (\ptwoan{mv.dpo-ot3.change.if}) and
gains little in mathematics (\ptwoan{mv.dpo-ot3.change.math}).

\FloatBarrier

\subsection{Enriched reference mixtures through reasoning SFT}
\label{app:phase2-enrichment}

The three enriched reference mixtures of the factorial undergo the reasoning SFT on OpenThoughts3 described in
Section~\ref{sec:phase2}, each from its Tulu3 SFT checkpoint of Section~\ref{sec:factorial},
with the 30K examples, five epochs and settings of MixtureVitae's reasoning SFT. Each pairs with its
pre-training dataset's matched-compute row of Table~\ref{tab:phase2_endpoints}: the same YaRN extension of
the 4K base, from the factorial's own Tulu3 SFT checkpoint. FineWeb-Edu's two Tulu3 SFT runs,
with and without front-loading, ran on different numbers of GPUs with the same global batch of
128 samples per step and otherwise the same settings.

The eight checkpoints were evaluated together under Protocol~B.
Table~\ref{tab:phase2_endpoints_full} gives every task before and after the post-training, with SDs.
The three changes, and in each pre-training dataset the difference between the gains with and without
enrichment on the suite average and on MATH500, form one Benjamini--Hochberg family of
\ptwoan{count.enrichment-family} contrasts, apart from the family of
Table~\ref{tab:phase2_change_intervals}. Enrichment adds
\ptwoan{enrichment.comma.difference.avg} points \ptwoan{enrichment.comma.difference.avg.ci} to
the gain for Comma0.1, \ptwoan{enrichment.nemotron.difference.avg}
\ptwoan{enrichment.nemotron.difference.avg.ci} for Nemotron-CC-HQ and
\ptwoan{enrichment.fineweb.difference.avg} \ptwoan{enrichment.fineweb.difference.avg.ci} for
FineWeb-Edu, and \ptwoan{enrichment.difference.m500.min} to
\ptwoan{enrichment.difference.m500.max} points to the MATH500 gain, each with \ptwoan{enrichment.difference.qmax}. These
contrasts were not analyzed without the identified overlap items (Table~\ref{tab:overlap_summary}).

The arms' copy of the subset is close to, but not the same as, MixtureVitae's. It holds less
\texttt{formatted\_text} (Appendix~\ref{app:subset}) and \psetup{fl.arms.ot2.extra} more
OpenThoughts2 documents (\psetup{fl.arms.ot2.extra.tokens}B tokens), which the overlap audit of
Section~\ref{sec:methods-decontam} did not cover. The items that the audit identified in the
subset are in these arms' pretraining data as in MixtureVitae's. AIME25 and GSM8K pass no
sampling seed to the inference engine, and in these eight checkpoints' records two of their runs
can share every answer, so their SDs understate how much sampled answers vary. The other Phase~2
records were not checked for this.

\subsection{Language understanding across training routes}

Table~\ref{tab:lang_eval_ot3_phase2} gives the language suite after reasoning post-training,
Table~\ref{tab:language_changes} the changes with intervals, and
Table~\ref{tab:language_changes_mv} MixtureVitae's changes by task. The scores are percent accuracy,
normalized for ARC-C, ARC-E, HellaSwag, OBQA and PIQA, with the seed for selecting prompt examples used in the
paper's language tables. The seeds change only the few-shot examples, so the intervals describe
the sample of questions, not training variation. Measured on the same
questions, MV's average stays near its 16K extended checkpoint on every route: the main route,
Tulu3 SFT then OT3-30K, changes it by \langci{mv.sft-ot3.from-base.avg}
(\langci{mv.sft-ot3.from-base.avg.lo} to \langci{mv.sft-ot3.from-base.avg.hi}) points, the full
pipeline by \langci{mv.dpo-ot3.from-base.avg} (\langci{mv.dpo-ot3.from-base.avg.lo} to
\langci{mv.dpo-ot3.from-base.avg.hi}), and OT3-30K without Tulu3 by \langci{mv.ot3.change.avg}
(\langci{mv.ot3.change.avg.lo} to \langci{mv.ot3.change.avg.hi}). ARC-C is the exception: it
falls on every route through Phase~1, by \langci{mv.dpo.from-base.arc-c} points through SFT and
DPO, \langci{mv.sft-ot3.from-base.arc-c} through the main route and
\langci{mv.dpo-ot3.from-base.arc-c} through the full pipeline. Comma0.1 loses
\langci{comma.sft-ot3.from-base.avg} and \langci{comma.dpo-ot3.from-base.avg} points on its two
routes, both with intervals below zero, and Qwen2.5 and Qwen3 end
\plang{phase2.qwen25.loss.avg.range} and \plang{phase2.qwen3.loss.avg.range} points below their
base models.

\begin{table}[htbp]
\centering
\caption{Language suite results after Phase 2 OpenThoughts3 30K post-training for the models evaluated in the OT3 experiments. MV-16K's general language understanding stays near its base level, after OT3 from the SFT checkpoint, after the full pipeline and after direct OT3 post-training from the 16K extended checkpoint alike. Each value is one run, printed with one decimal, and Avg is the mean of the eleven tasks. Nemotron-16k is the YaRN-extended 16K model of Table~\ref{tab:lang_eval_table2}, the one of the reasoning tables.}
\label{tab:lang_eval_ot3_phase2}
\scriptsize
\setlength{\tabcolsep}{2pt}
\begin{tabular}{lrrrrrrrrrrrr}
\toprule
\textbf{Model} & \textbf{ARC-C} & \textbf{ARC-E} & \textbf{BoolQ} & \textbf{CSQA} & \textbf{COPA} & \textbf{HellaS} & \textbf{LAMBADA} & \textbf{MMLU} & \textbf{OBQA} & \textbf{PIQA} & \textbf{WinoG} & \textbf{Avg} \\
\midrule
MV-16k &  &  &  &  &  &  &  &  &  &  &  &  \\
\quad $\to$SFT $\to$OT3-30K & 39.3 & 70.3 & 73.5 & 49.6 & 71.0 & 55.2 & 49.0 & 41.3 & 34.4 & 70.1 & 58.6 & 55.7 \\
\quad $\to$SFT $\to$DPO $\to$OT3-30K & 39.7 & 70.0 & 73.3 & 50.4 & 71.0 & 55.5 & 48.9 & 41.3 & 33.8 & 70.4 & 58.9 & 55.7 \\
\quad $\to$OT3-30K (\textbf{without Tulu3}) & 42.5 & 70.9 & 74.5 & 49.1 & 69.0 & 54.1 & 48.7 & 41.3 & 33.2 & 70.1 & 58.6 & 55.6 \\
\midrule
\addlinespace[0.3em]
Comma-16k &  &  &  &  &  &  &  &  &  &  &  &  \\
\quad $\to$SFT $\to$OT3-30K & 38.0 & 66.5 & 66.1 & 21.6 & 71.0 & 53.8 & 53.7 & 27.6 & 33.8 & 71.4 & 60.9 & 51.3 \\
\quad $\to$SFT $\to$DPO $\to$OT3-30K & 36.0 & 65.8 & 65.1 & 22.0 & 73.0 & 51.1 & 49.3 & 27.5 & 33.4 & 70.1 & 58.9 & 50.2 \\
\midrule
\addlinespace[0.3em]
FineWeb-Edu-16k &  &  &  &  &  &  &  &  &  &  &  &  \\
\quad $\to$SFT $\to$OT3-30K & 47.4 & 78.5 & 69.5 & 21.4 & 83.0 & 66.7 & 54.0 & 26.8 & 40.8 & 77.1 & 63.2 & 57.1 \\
\midrule
\addlinespace[0.3em]
Nemotron-16k &  &  &  &  &  &  &  &  &  &  &  &  \\
\quad $\to$SFT $\to$OT3-30K & 51.6 & 80.7 & 77.9 & 52.2 & 84.0 & 72.0 & 57.2 & 45.5 & 43.0 & 78.6 & 65.4 & 64.4 \\
\quad $\to$SFT $\to$DPO $\to$OT3-30K & 51.8 & 80.7 & 77.8 & 51.9 & 84.0 & 72.0 & 57.2 & 45.5 & 43.0 & 78.8 & 65.4 & 64.4 \\
\midrule
\addlinespace[0.3em]
Qwen2.5-1.5B &  &  &  &  &  &  &  &  &  &  &  &  \\
\quad $\to$SFT $\to$OT3-30K & 50.8 & 78.1 & 76.7 & 72.8 & 84.0 & 67.3 & 46.3 & 58.8 & 41.2 & 76.9 & 63.1 & 65.1 \\
\quad $\to$SFT $\to$DPO $\to$OT3-30K & 50.9 & 78.0 & 76.9 & 72.6 & 84.0 & 67.5 & 46.2 & 58.8 & 40.6 & 77.0 & 63.3 & 65.1 \\
\midrule
\addlinespace[0.3em]
Qwen3-1.7B &  &  &  &  &  &  &  &  &  &  &  &  \\
\quad $\to$SFT $\to$OT3-30K & 49.1 & 76.1 & 74.5 & 65.0 & 81.0 & 59.3 & 42.8 & 53.0 & 38.6 & 74.0 & 60.5 & 61.3 \\
\quad $\to$SFT $\to$DPO $\to$OT3-30K & 49.0 & 75.8 & 74.8 & 64.5 & 81.0 & 59.5 & 43.0 & 53.1 & 38.6 & 73.6 & 60.5 & 61.2 \\
\midrule
\addlinespace[0.3em]
SmolLM2-1.7B-16k &  &  &  &  &  &  &  &  &  &  &  &  \\
\quad $\to$SFT $\to$OT3-30K & 52.6 & 80.8 & 70.4 & 58.6 & 88.0 & 70.9 & 64.1 & 44.4 & 43.0 & 77.5 & 66.1 & 65.1 \\
SmolLM2-1.7B-Instruct-16k &  &  &  &  &  &  &  &  &  &  &  &  \\
\quad $\to$OT3-30K & 51.4 & 79.4 & 75.9 & 62.2 & 83.0 & 71.1 & 58.6 & 47.4 & 44.4 & 77.9 & 65.7 & 65.2 \\
\bottomrule
\end{tabular}
\end{table}

\begin{table}[t]
\centering
\caption{MixtureVitae: change on each language task at each training step, in points, and the 11-task average with two decimals. Each task cell is the estimated change, and Table~\ref{tab:language_changes} gives the interval of the average. Bold marks a change with q $<$ 0.05 after the Benjamini-Hochberg correction over the model's per-task changes. Same records and conventions as Table~\ref{tab:language_changes}.}
\label{tab:language_changes_mv}
\scriptsize
\setlength{\tabcolsep}{1.6pt}
\begin{tabular}{@{}lrrrrrrrrrrrr@{}}
\toprule
\textbf{Change} & \textbf{ARC-C} & \textbf{ARC-E} & \textbf{BoolQ} & \textbf{CSQA} & \textbf{COPA} & \textbf{HellaS} & \textbf{LAMBADA} & \textbf{MMLU} & \textbf{OBQA} & \textbf{PIQA} & \textbf{WinoG} & \textbf{Avg} \\
\midrule
Base, 4K $\to$ base, 16K & +1.4 & +0.5 & $-$0.9 & $-$2.5 & $-$4.0 & \textbf{$-$1.4} & \textbf{+1.2} & $-$0.9 & $-$2.4 & $-$0.7 & +0.2 & $-$0.87 \\
Base, 16K $\to$ SFT & \textbf{$-$2.5} & $-$1.2 & +0.3 & +1.6 & +2.0 & \textbf{+1.8} & +0.6 & +0.8 & \textbf{+2.4} & +0.1 & $-$0.5 & +0.49 \\
SFT $\to$ SFT, DPO & +0.0 & \textbf{+0.3} & $-$0.1 & $-$0.1 & +0.0 & \textbf{+0.1} & +0.2 & +0.1 & +0.2 & $-$0.1 & $-$0.1 & +0.06 \\
Base, 16K $\to$ OT3-30K & +0.9 & $-$0.5 & \textbf{+1.9} & +0.3 & +2.0 & \textbf{+1.0} & $-$0.7 & +0.2 & +1.4 & +0.4 & +0.7 & +0.68 \\
SFT $\to$ SFT, OT3-30K & +0.2 & +0.1 & +0.6 & $-$0.7 & +2.0 & +0.4 & \textbf{$-$1.0} & $-$0.6 & +0.2 & +0.3 & +1.2 & +0.23 \\
SFT, DPO $\to$ SFT, DPO, OT3-30K & +0.5 & $-$0.5 & +0.4 & +0.1 & +2.0 & \textbf{+0.4} & \textbf{$-$1.3} & \textbf{$-$0.7} & $-$0.6 & +0.6 & +1.5 & +0.23 \\
Base, 16K $\Rightarrow$ SFT, DPO & \textbf{$-$2.5} & $-$0.9 & +0.3 & +1.5 & +2.0 & \textbf{+1.9} & +0.8 & +0.9 & \textbf{+2.6} & +0.1 & $-$0.6 & +0.56 \\
Base, 16K $\Rightarrow$ SFT, OT3-30K & \textbf{$-$2.3} & $-$1.1 & +0.9 & +0.8 & +4.0 & \textbf{+2.1} & $-$0.4 & +0.2 & \textbf{+2.6} & +0.4 & +0.7 & +0.72 \\
Base, 16K $\Rightarrow$ SFT, DPO, OT3-30K & $-$2.0 & \textbf{$-$1.4} & +0.7 & +1.6 & +4.0 & \textbf{+2.3} & $-$0.5 & +0.3 & +2.0 & +0.7 & +0.9 & +0.78 \\
\bottomrule
\end{tabular}
\end{table}

\begin{table}[t]
\centering
\caption{Changes in the 11-task language average at each training step, with 95\% intervals. Each change is a checkpoint minus the checkpoint it was trained from, except those marked $\Rightarrow$, which span several training steps. The intervals resample the questions within each task, with 2{,}000 replicates, and $q$ is Benjamini--Hochberg corrected over the average changes of each model. The last column averages each question over the three seeds for selecting prompt examples. FineWeb-Edu's 16K extended checkpoint is the one its 16K SFT checkpoint was trained from. Nemotron-CC-HQ's checkpoints are those of Table~\ref{tab:lang_eval_ot3_phase2}, the YaRN-extended model of the reasoning tables.}
\label{tab:language_changes}
\scriptsize
\setlength{\tabcolsep}{3pt}
\begin{tabular}{llrrlrl}
\toprule
\textbf{Model} & \textbf{Change} & \textbf{From} & \textbf{To} & \textbf{Change [95\% CI]} & $q$ & \textbf{Three seeds} \\
\midrule
MixtureVitae & Base, 4K $\to$ base, 16K & 55.82 & 54.96 & $-$0.87 [$-$1.56, $-$0.15] & 0.042 & $-$0.96 [$-$1.61, $-$0.24] \\
 & Base, 16K $\to$ SFT & 54.96 & 55.45 & +0.49 [$-$0.12, +1.13] & 0.167 & +0.50 [$-$0.08, +1.10] \\
 & SFT $\to$ SFT, DPO & 55.45 & 55.51 & +0.06 [$-$0.01, +0.13] & 0.152 & +0.10 [+0.04, +0.16] \\
 & Base, 16K $\to$ OT3-30K & 54.96 & 55.64 & +0.68 [+0.30, +1.10] & 0.004 & +0.68 [+0.33, +1.03] \\
 & SFT $\to$ SFT, OT3-30K & 55.45 & 55.68 & +0.23 [$-$0.23, +0.66] & 0.344 & +0.34 [$-$0.09, +0.77] \\
 & SFT, DPO $\to$ SFT, DPO, OT3-30K & 55.51 & 55.74 & +0.23 [$-$0.24, +0.67] & 0.344 & +0.27 [$-$0.17, +0.69] \\
 & Base, 16K $\Rightarrow$ SFT, DPO & 54.96 & 55.51 & +0.56 [$-$0.07, +1.18] & 0.152 & +0.60 [+0.01, +1.20] \\
 & Base, 16K $\Rightarrow$ SFT, OT3-30K & 54.96 & 55.68 & +0.72 [+0.12, +1.35] & 0.042 & +0.84 [+0.26, +1.42] \\
 & Base, 16K $\Rightarrow$ SFT, DPO, OT3-30K & 54.96 & 55.74 & +0.78 [+0.19, +1.41] & 0.042 & +0.86 [+0.28, +1.44] \\
\midrule
Comma0.1 & Base, 4K $\to$ base, 16K & 50.05 & 52.10 & +2.05 [+1.38, +2.76] & 0.002 & +2.00 [+1.37, +2.67] \\
 & Base, 16K $\to$ SFT & 52.10 & 51.15 & $-$0.95 [$-$1.58, $-$0.29] & 0.005 & $-$0.82 [$-$1.41, $-$0.21] \\
 & SFT $\to$ SFT, DPO & 51.15 & 51.34 & +0.20 [+0.04, +0.42] & 0.007 & +0.21 [+0.08, +0.42] \\
 & SFT $\to$ SFT, OT3-30K & 51.15 & 51.30 & +0.16 [$-$0.42, +0.71] & 0.613 & +0.21 [$-$0.32, +0.70] \\
 & SFT, DPO $\to$ SFT, DPO, OT3-30K & 51.34 & 50.21 & $-$1.14 [$-$1.79, $-$0.47] & 0.004 & $-$1.30 [$-$1.89, $-$0.69] \\
 & Base, 16K $\Rightarrow$ SFT, DPO & 52.10 & 51.34 & $-$0.75 [$-$1.37, $-$0.13] & 0.018 & $-$0.61 [$-$1.18, $-$0.04] \\
 & Base, 16K $\Rightarrow$ SFT, OT3-30K & 52.10 & 51.30 & $-$0.80 [$-$1.45, $-$0.18] & 0.010 & $-$0.61 [$-$1.26, $-$0.06] \\
 & Base, 16K $\Rightarrow$ SFT, DPO, OT3-30K & 52.10 & 50.21 & $-$1.89 [$-$2.55, $-$1.28] & 0.002 & $-$1.91 [$-$2.52, $-$1.33] \\
\midrule
Nemotron-CC-HQ & Base, 4K $\to$ base, 16K & 64.17 & 64.06 & $-$0.11 [$-$0.56, +0.35] & 0.751 & $-$0.13 [$-$0.59, +0.30] \\
 & Base, 16K $\to$ SFT & 64.06 & 64.38 & +0.31 [$-$0.17, +0.82] & 0.479 & +0.38 [$-$0.10, +0.88] \\
 & SFT $\to$ SFT, DPO & 64.38 & 64.54 & +0.17 [+0.04, +0.30] & 0.068 & +0.11 [+0.00, +0.22] \\
 & SFT $\to$ SFT, OT3-30K & 64.38 & 64.37 & +0.00 [$-$0.48, +0.48] & 0.965 & +0.00 [$-$0.48, +0.44] \\
 & SFT, DPO $\to$ SFT, DPO, OT3-30K & 64.54 & 64.38 & $-$0.16 [$-$0.67, +0.32] & 0.699 & $-$0.08 [$-$0.56, +0.38] \\
 & Base, 16K $\Rightarrow$ SFT, DPO & 64.06 & 64.54 & +0.48 [$-$0.01, +0.97] & 0.230 & +0.49 [+0.01, +0.98] \\
 & Base, 16K $\Rightarrow$ SFT, OT3-30K & 64.06 & 64.37 & +0.31 [$-$0.25, +0.89] & 0.479 & +0.38 [$-$0.14, +0.90] \\
 & Base, 16K $\Rightarrow$ SFT, DPO, OT3-30K & 64.06 & 64.38 & +0.32 [$-$0.24, +0.90] & 0.479 & +0.42 [$-$0.10, +0.93] \\
\midrule
FineWeb-Edu & Base, 4K $\to$ SFT, 4K & 56.75 & 57.37 & +0.62 [+0.07, +1.15] & 0.081 & +0.79 [+0.26, +1.27] \\
 & SFT, 4K $\to$ SFT, DPO, 4K & 57.37 & 57.46 & +0.09 [+0.03, +0.15] & 0.012 & +0.08 [+0.04, +0.14] \\
 & Base, 4K $\to$ base, 16K & 56.75 & 57.30 & +0.55 [+0.00, +1.10] & 0.097 & +0.63 [+0.12, +1.17] \\
 & Base, 16K $\to$ SFT & 57.30 & 56.78 & $-$0.52 [$-$1.11, +0.04] & 0.105 & $-$0.47 [$-$1.02, +0.07] \\
 & SFT $\to$ SFT, DPO & 56.78 & 56.84 & +0.06 [+0.01, +0.11] & 0.070 & +0.06 [+0.02, +0.10] \\
 & SFT $\to$ SFT, OT3-30K & 56.78 & 57.12 & +0.34 [$-$0.13, +0.81] & 0.164 & +0.31 [$-$0.14, +0.77] \\
 & Base, 16K $\Rightarrow$ SFT, DPO & 57.30 & 56.84 & $-$0.46 [$-$1.05, +0.09] & 0.139 & $-$0.41 [$-$0.96, +0.13] \\
 & Base, 16K $\Rightarrow$ SFT, OT3-30K & 57.30 & 57.12 & $-$0.18 [$-$0.80, +0.46] & 0.568 & $-$0.15 [$-$0.77, +0.45] \\
\bottomrule
\end{tabular}
\end{table}

\subsection{How the answers end}

A score can fall because answers are wrong or because they do not finish.
Panel (a) of Table~\ref{tab:phase2_cutoff} gives the share of answers near the generation
limit of Table~\ref{tab:eval-settings-B}, and panel (b) the share with no final answer or, for
code, no code block. After OpenThoughts3,
\ptwoan{cutoff.matched.sft-ot3.but-gsm8k.min} to
\ptwoan{cutoff.matched.sft-ot3.but-gsm8k.max}\% of the matched-compute references' answers are
near the limit on every task but GSM8K, against at most \ptwoan{cutoff.matched.sft.max}\% at
their Tulu3 SFT checkpoints, so their declines coincide with answers that do not finish. MV's
answers are near the limit less often, on \ptwoan{mv.sft-ot3.cutoff.m500}\% of MATH500. Qwen3
shows the other pattern: at most \ptwoan{cutoff.qwen3.sft-ot3.max}\% of its answers are near
the limit, while the grader finds no final answer in \ptwoan{noanswer.qwen3.sft-ot3.math.min} to
\ptwoan{noanswer.qwen3.sft-ot3.math.max}\% of its answers on AIME24, AIME25, AMC23 and MATH500.
On IFEval the share near the limit rises under the post-training, from \ptwoan{mv.sft.cutoff.ife}\% to
\ptwoan{mv.sft-ot3.cutoff.ife}\% for MV and to \ptwoan{cutoff.matched.sft-ot3.ife.min} to
\ptwoan{cutoff.matched.sft-ot3.ife.max}\% for the matched-compute references. Through Phase~1,
MV's answers are near the limit less often than at its 16K extended checkpoint: under
Protocol~B, the Phase~1 decline is not accompanied by an increase in outputs near the generation limit. The share
of answers without an extracted final answer does rise, from \ptwoan{mv.base.noanswer.m500}\% to
\ptwoan{mv.sft.noanswer.m500}\% on MATH500 and from \ptwoan{mv.base.noanswer.jee}\% to
\ptwoan{mv.sft.noanswer.jee}\% on JEEBench.

\begin{table}[t]
\centering
\caption{\textbf{How the Phase 2 answers end.} Shares of the answers, in percent over the three runs, for the checkpoints of Tables~\ref{tab:phase2_endpoints_full} and~\ref{tab:ot3_pretrain_ablation}, excluding the additional front-loading controls of Appendix~\ref{app:phase2-enrichment}. (a) Answers whose length, counted with each checkpoint's own tokenizer, is at least 95\% of the generation limit of Table~\ref{tab:eval-settings-B}, since re-encoding a sampled answer can give a few percent fewer tokens than were generated. This is a length criterion, not the reason a generation stopped. (b) For the mathematics and science tasks, answers from which the grader extracts no final answer, so that the answer is scored wrong. For the code tasks, answers with no code block, which the checker then runs whole, so that they are not scored wrong for that reason alone. GSM8K and GPQA-Diamond are left out of (b), because their graders take an answer from every response, and IFEval has no answer to extract. A dash marks a cell whose records do not hold the extracted answer or code.}
\label{tab:phase2_cutoff}
\label{tab:phase2_no_answer}
\scriptsize
\setlength{\tabcolsep}{2pt}
\textbf{(a) Answers near the generation limit}\par\smallskip
\begin{tabular}{lrrrrrrrrrrr}
\toprule
\textbf{Model} & \textbf{A24} & \textbf{A25} & \textbf{AMC} & \textbf{M500} & \textbf{GSM8K} & \textbf{HE} & \textbf{LCB} & \textbf{MBPP} & \textbf{GPQA} & \textbf{JEE} & \textbf{IFE} \\
\midrule
\multicolumn{12}{l}{\emph{MixtureVitae-16K}} \\
\quad 16K extended checkpoint & 21.1 & 13.3 & 14.2 & 6.1 & 0.0 & 0.0 & 9.8 & 0.3 & 0.0 & 0.1 & 1.1 \\
\quad $\to$ OT3-30K (without Tulu3) & 77.8 & 57.8 & 40.0 & 18.1 & 0.3 & 38.2 & 80.6 & 42.9 & 32.2 & 46.9 & 21.5 \\
\quad $\to$ SFT & 0.0 & 10.0 & 1.7 & 0.3 & 0.5 & 0.9 & 0.2 & 0.2 & 0.0 & 0.5 & 3.7 \\
\quad $\to$ SFT $\to$ OT3-30K & 70.0 & 65.6 & 36.7 & 15.9 & 3.8 & 22.8 & 80.6 & 42.2 & 31.3 & 47.0 & 17.4 \\
\quad $\to$ SFT $\to$ DPO & 0.0 & 7.8 & 0.0 & 0.3 & 0.5 & 0.2 & 0.4 & 0.1 & 0.0 & 0.5 & 3.1 \\
\quad $\to$ SFT $\to$ DPO $\to$ OT3-30K & 24.4 & 31.1 & 9.2 & 12.5 & 1.3 & 6.9 & 4.4 & 1.7 & 15.7 & 12.2 & 24.0 \\
\midrule
\emph{FineWeb-Edu-16K}, Tulu3 SFT & 3.3 & 12.2 & 0.0 & 2.2 & 1.4 & 2.4 & 5.3 & 1.8 & 0.2 & 3.2 & 1.9 \\
\quad $\to$ OT3-30K & 86.7 & 91.1 & 84.2 & 82.0 & 14.5 & 97.4 & 99.6 & 96.7 & 84.7 & 83.1 & 79.9 \\
\midrule
\emph{Nemotron-CC-HQ-16K}, Tulu3 SFT & 4.4 & 12.2 & 0.8 & 1.3 & 1.7 & 1.8 & 2.6 & 0.7 & 0.0 & 1.9 & 4.7 \\
\quad $\to$ OT3-30K & 86.7 & 100.0 & 73.3 & 70.3 & 19.4 & 87.6 & 98.1 & 92.8 & 53.2 & 62.1 & 64.9 \\
\midrule
\emph{Comma0.1-16K}, Tulu3 SFT & 3.3 & 11.1 & 3.3 & 1.8 & 2.0 & 0.0 & 0.9 & 0.5 & 0.0 & 1.7 & 3.2 \\
\quad $\to$ OT3-30K & 85.6 & 100.0 & 86.7 & 79.0 & 11.9 & 91.1 & 99.3 & 95.1 & 68.0 & 79.0 & 71.9 \\
\midrule
\emph{SmolLM2-16K}, Tulu3 SFT & 1.1 & 7.8 & 0.0 & 0.8 & 3.8 & 0.6 & 0.5 & 0.3 & 0.0 & 1.5 & 3.5 \\
\quad $\to$ OT3-30K & 77.8 & 91.1 & 72.5 & 61.1 & 25.2 & 27.8 & 61.7 & 47.5 & 3.4 & 74.2 & 6.9 \\
\midrule
\emph{Qwen2.5-1.5B}, Tulu3 SFT & 2.2 & 1.1 & 1.7 & 0.2 & 0.3 & 0.0 & 0.4 & 0.1 & 0.0 & 0.5 & 3.6 \\
\quad $\to$ OT3-30K & 64.4 & 73.3 & 48.3 & 57.1 & 8.6 & 90.2 & 93.6 & 84.0 & 63.3 & 42.6 & 91.3 \\
\midrule
\emph{Qwen3-1.7B}, Tulu3 SFT & 1.1 & 1.1 & 0.0 & 0.4 & 0.3 & 0.2 & 0.3 & 0.0 & 0.0 & 0.3 & 3.3 \\
\quad $\to$ OT3-30K & 0.0 & 0.0 & 0.0 & 0.0 & 0.0 & 0.0 & 0.1 & 0.0 & 0.0 & 0.0 & 0.0 \\
\midrule
\multicolumn{12}{l}{\emph{OT3-excluded MixtureVitae-16K}} \\
\quad Base without OT3, before reasoning post-training & 0.0 & 0.0 & 0.0 & 0.0 & 0.1 & 0.0 & 0.1 & 0.0 & 0.0 & 0.0 & 0.3 \\
\quad OT3 removed from pretraining, $\to$ OT3-30K & 0.0 & 0.0 & 0.0 & 0.0 & 0.4 & 0.0 & 26.1 & 0.2 & 0.0 & 0.0 & 2.5 \\
\bottomrule
\end{tabular}
\par\bigskip
\textbf{(b) No final answer, or no code block}\par\smallskip
\setlength{\tabcolsep}{2pt}
\begin{tabular}{lrrrrrrrr}
\toprule
\textbf{Model} & \textbf{A24} & \textbf{A25} & \textbf{AMC} & \textbf{M500} & \textbf{HE} & \textbf{LCB} & \textbf{MBPP} & \textbf{JEE} \\
\midrule
\multicolumn{9}{l}{\emph{MixtureVitae-16K}} \\
\quad 16K extended checkpoint & 18.9 & 16.7 & 15.0 & 6.9 & 0.0 & 5.8 & 0.0 & 3.9 \\
\quad $\to$ OT3-30K (without Tulu3) & 71.1 & 52.2 & 35.0 & 15.2 & 4.3 & 32.6 & 5.4 & 39.7 \\
\quad $\to$ SFT & 24.4 & 16.7 & 19.2 & 15.3 & -- & 0.0 & -- & 23.0 \\
\quad $\to$ SFT $\to$ OT3-30K & 65.6 & 58.9 & 30.8 & 13.0 & 5.3 & 33.6 & 7.0 & 38.9 \\
\quad $\to$ SFT $\to$ DPO & 23.3 & 21.1 & 11.7 & 13.8 & 0.0 & 0.0 & 0.0 & 20.6 \\
\quad $\to$ SFT $\to$ DPO $\to$ OT3-30K & 16.7 & 15.6 & 4.2 & 5.8 & 0.0 & 0.9 & 0.1 & 4.7 \\
\midrule
\emph{FineWeb-Edu-16K}, Tulu3 SFT & 58.9 & 63.3 & 55.0 & 58.2 & 0.4 & 0.7 & 0.9 & 43.9 \\
\quad $\to$ OT3-30K & 77.8 & 90.0 & 70.8 & 71.3 & 16.1 & 60.5 & 13.2 & 71.0 \\
\midrule
\emph{Nemotron-CC-HQ-16K}, Tulu3 SFT & 45.6 & 51.1 & 33.3 & 44.3 & 0.0 & 74.3 & 8.8 & 45.8 \\
\quad $\to$ OT3-30K & 75.6 & -- & 66.7 & 60.4 & 0.0 & 98.2 & 88.7 & 49.1 \\
\midrule
\emph{Comma0.1-16K}, Tulu3 SFT & 47.8 & 23.3 & 50.0 & 39.6 & 1.2 & 0.1 & 0.0 & 15.8 \\
\quad $\to$ OT3-30K & 80.0 & 97.8 & 78.3 & 67.1 & 9.1 & 53.3 & 5.0 & 66.9 \\
\midrule
\emph{SmolLM2-16K}, Tulu3 SFT & 31.1 & 23.3 & 22.5 & 22.8 & 0.2 & 0.0 & 0.0 & 10.6 \\
\quad $\to$ OT3-30K & 81.1 & 94.4 & 65.8 & 54.1 & 0.8 & 6.4 & 3.4 & 59.8 \\
\midrule
\emph{Qwen2.5-1.5B}, Tulu3 SFT & -- & -- & -- & 11.8 & 0.0 & 0.0 & 0.1 & 27.1 \\
\quad $\to$ OT3-30K & 42.2 & 55.6 & 20.8 & 21.3 & 3.0 & 23.6 & 2.3 & 19.3 \\
\midrule
\emph{Qwen3-1.7B}, Tulu3 SFT & 5.6 & 1.1 & 12.5 & 16.2 & 0.0 & 0.0 & 0.0 & 10.5 \\
\quad $\to$ OT3-30K & 95.6 & 90.0 & 85.0 & 76.2 & 0.8 & 36.7 & 7.1 & 79.4 \\
\midrule
\multicolumn{9}{l}{\emph{OT3-excluded MixtureVitae-16K}} \\
\quad Base without OT3, before reasoning post-training & -- & -- & -- & 6.1 & 0.0 & 0.0 & 0.0 & 4.5 \\
\quad OT3 removed from pretraining, $\to$ OT3-30K & 13.3 & 8.9 & 3.3 & 6.5 & 0.0 & 12.3 & 0.1 & 19.4 \\
\bottomrule
\end{tabular}

\end{table}

\FloatBarrier

\section{Auxiliary experiments}
\label{app:auxiliary}

Four smaller experiments, each with its reasoning and language results: the mixture
composition ablation of Section~\ref{sec:ablations}, the historical filtering, a 0.4B comparison
and prompt token loss masking. Every reasoning table of this appendix is under Protocol~A
(Table~\ref{tab:eval-settings-A}), as the mean and sample SD over decoding seeds 42, 1234 and
2025. Every language table gives one run, with one decimal, and Avg is the mean of the eleven
tasks.

\subsection{Mixture composition at a 100B budget}
\label{app:mixture100b}
\label{sec:mix_comp_ablate}

At a 100B-token budget, the full MixtureVitae mixture (MV-100) is compared with two variants
that remove either the instruction and reasoning subset (MV-noinstruct) or the curated web
subset (MV-noweb), each followed by the same 16K extension and Phase~1 pipeline
(Tables~\ref{tab:evalchemy_table1} and~\ref{tab:lang_eval_table1}). Removing the
instruction and reasoning subset lowers the reasoning suite average at every stage and context
length, by \pstat{abl.noinst.suite.max} to \pstat{abl.noinst.suite.min} points with every
interval below zero (Table~\ref{tab:stat-summary-ablation}), and after SFT at 16K the largest
losses are on GSM8K, HumanEval and MBPP. Removing the curated web subset is never significantly
worse than the full mixture, and it is ahead at four of the six stages and context lengths. On
the language suite, removing the subset costs \plang{abl.noinst-gap.avg.range} points that
Phase~1 does not close, while removing the web subset stays within
\plang{abl.noweb-gap.avg.max} points of the full mixture. These results agree with the
composition dependence seen at 300B. They do not show how the variants would respond to other
post-training recipes or budgets.

\begin{table}[ht]
\centering
\caption{Reasoning suite of the 100B-token mixture composition ablation: the full MixtureVitae mixture (MV) and the variants without the instruction and reasoning subset (MV-noinstruct) and without the curated web subset (MV-noweb), before and after Phase~1.}
\label{tab:evalchemy_table1}
\footnotesize
\setlength{\tabcolsep}{3pt}
\begin{tabular}{lrrrrr}
\toprule
\multicolumn{6}{l}{\textbf{(a) Mathematics}} \\
\midrule
\textbf{Model} & \textbf{A24} & \textbf{A25} & \textbf{AMC} & \textbf{M500} & \textbf{GSM8K} \\
\midrule
MV-noinstruct & 0.0$\pm$0.00 & 0.0$\pm$0.00 & 0.0$\pm$0.00 & 0.4$\pm$0.00 & 2.1$\pm$0.00 \\
\quad $\to$ SFT & 0.0$\pm$0.00 & 0.0$\pm$0.00 & 0.8$\pm$1.44 & 2.3$\pm$0.12 & 3.9$\pm$0.00 \\
\quad $\to$ SFT $\to$ DPO & 0.0$\pm$0.00 & 0.0$\pm$0.00 & 4.2$\pm$1.44 & 2.6$\pm$0.35 & 4.0$\pm$0.00 \\
\midrule
\addlinespace[0.3em]
MV-noinstruct-16k & 0.0$\pm$0.00 & 0.0$\pm$0.00 & 0.0$\pm$0.00 & 1.9$\pm$0.31 & 4.2$\pm$0.00 \\
\quad $\to$ SFT & 0.0$\pm$0.00 & 0.0$\pm$0.00 & 0.0$\pm$0.00 & 1.8$\pm$0.20 & 4.5$\pm$0.00 \\
\quad $\to$ SFT $\to$ DPO & 0.0$\pm$0.00 & 0.0$\pm$0.00 & 0.0$\pm$0.00 & 2.4$\pm$0.35 & 4.8$\pm$0.00 \\
\midrule
\addlinespace[0.3em]
MV-noweb & 1.1$\pm$1.92 & 0.0$\pm$0.00 & 14.2$\pm$3.82 & 27.3$\pm$0.64 & 42.7$\pm$0.00 \\
\quad $\to$ SFT & 0.0$\pm$0.00 & 0.0$\pm$0.00 & 7.5$\pm$0.00 & 13.0$\pm$0.20 & 35.8$\pm$0.00 \\
\quad $\to$ SFT $\to$ DPO & 0.0$\pm$0.00 & 0.0$\pm$0.00 & 12.5$\pm$0.00 & 16.9$\pm$0.46 & 36.6$\pm$0.00 \\
\midrule
\addlinespace[0.3em]
MV-noweb-16k & 0.0$\pm$0.00 & 3.3$\pm$0.00 & 10.0$\pm$0.00 & 34.0$\pm$0.69 & 44.6$\pm$0.00 \\
\quad $\to$ SFT & 3.3$\pm$0.00 & 0.0$\pm$0.00 & 7.5$\pm$0.00 & 22.8$\pm$0.53 & 33.4$\pm$0.00 \\
\quad $\to$ SFT $\to$ DPO & 5.6$\pm$1.92 & 0.0$\pm$0.00 & 10.0$\pm$0.00 & 22.9$\pm$1.17 & 34.3$\pm$0.00 \\
\midrule
\addlinespace[0.3em]
MV & 0.0$\pm$0.00 & 0.0$\pm$0.00 & 2.5$\pm$0.00 & 14.3$\pm$0.42 & 42.7$\pm$0.00 \\
\quad $\to$ SFT & 0.0$\pm$0.00 & 0.0$\pm$0.00 & 5.8$\pm$1.44 & 10.3$\pm$0.23 & 37.8$\pm$0.00 \\
\quad $\to$ SFT $\to$ DPO & 0.0$\pm$0.00 & 0.0$\pm$0.00 & 6.7$\pm$1.44 & 12.0$\pm$0.53 & 38.7$\pm$0.00 \\
\midrule
\addlinespace[0.3em]
MV-16k & 0.0$\pm$0.00 & 0.0$\pm$0.00 & 9.2$\pm$1.44 & 33.9$\pm$0.12 & 40.3$\pm$0.00 \\
\quad $\to$ SFT & 0.0$\pm$0.00 & 0.0$\pm$0.00 & 0.0$\pm$0.00 & 5.3$\pm$0.23 & 36.6$\pm$0.00 \\
\quad $\to$ SFT $\to$ DPO & 0.0$\pm$0.00 & 0.0$\pm$0.00 & 0.0$\pm$0.00 & 5.2$\pm$0.00 & 37.1$\pm$0.00 \\
\bottomrule
\end{tabular}
\par\medskip
\begin{tabular}{lrrrrrrr}
\toprule
\multicolumn{8}{l}{\textbf{(b) Code, science and instruction following, and the average}} \\
\midrule
\textbf{Model} & \textbf{HE} & \textbf{LCB} & \textbf{MBPP} & \textbf{GPQA} & \textbf{JEE} & \textbf{IFE} & \textbf{Avg} \\
\midrule
MV-noinstruct & 0.0$\pm$0.00 & 0.0$\pm$0.00 & 14.5$\pm$0.23 & 23.1$\pm$0.29 & 0.0$\pm$0.00 & 30.8$\pm$0.00 & 6.4$\pm$0.02 \\
\quad $\to$ SFT & 12.8$\pm$0.00 & 0.5$\pm$0.00 & 14.9$\pm$0.23 & 23.1$\pm$0.29 & 2.5$\pm$0.10 & 35.0$\pm$0.30 & 8.7$\pm$0.21 \\
\quad $\to$ SFT $\to$ DPO & 14.0$\pm$0.00 & 0.1$\pm$0.16 & 14.3$\pm$0.12 & 22.4$\pm$0.29 & 3.9$\pm$0.34 & 36.7$\pm$0.39 & 9.3$\pm$0.05 \\
\midrule
\addlinespace[0.3em]
MV-noinstruct-16k & 10.4$\pm$0.00 & 0.0$\pm$0.00 & 12.3$\pm$0.12 & 25.4$\pm$0.29 & 5.0$\pm$0.26 & 37.0$\pm$0.20 & 8.8$\pm$0.07 \\
\quad $\to$ SFT & 15.0$\pm$0.35 & 0.2$\pm$0.16 & 15.9$\pm$0.12 & 25.9$\pm$0.77 & 2.1$\pm$0.15 & 40.4$\pm$0.08 & 9.6$\pm$0.09 \\
\quad $\to$ SFT $\to$ DPO & 14.4$\pm$0.70 & 0.0$\pm$0.00 & 15.5$\pm$0.12 & 26.3$\pm$0.00 & 2.0$\pm$0.25 & 41.9$\pm$0.13 & 9.8$\pm$0.10 \\
\midrule
\addlinespace[0.3em]
MV-noweb & 43.7$\pm$0.35 & 4.8$\pm$0.41 & 33.0$\pm$0.00 & 19.9$\pm$0.77 & 3.1$\pm$0.25 & 31.3$\pm$0.26 & 20.1$\pm$0.43 \\
\quad $\to$ SFT & 44.1$\pm$0.35 & 0.9$\pm$0.16 & 37.3$\pm$0.31 & 26.3$\pm$0.00 & 3.2$\pm$0.34 & 40.5$\pm$0.20 & 19.0$\pm$0.04 \\
\quad $\to$ SFT $\to$ DPO & 44.1$\pm$0.35 & 0.6$\pm$0.16 & 37.1$\pm$0.23 & 25.6$\pm$0.29 & 4.3$\pm$0.28 & 40.8$\pm$0.23 & 19.9$\pm$0.11 \\
\midrule
\addlinespace[0.3em]
MV-noweb-16k & 39.0$\pm$0.00 & 2.1$\pm$0.41 & 36.4$\pm$0.00 & 21.7$\pm$0.00 & 6.0$\pm$0.46 & 41.4$\pm$0.27 & 21.7$\pm$0.09 \\
\quad $\to$ SFT & 41.3$\pm$0.35 & 1.9$\pm$0.27 & 34.7$\pm$0.12 & 23.1$\pm$0.29 & 3.6$\pm$0.32 & 43.5$\pm$0.49 & 19.6$\pm$0.09 \\
\quad $\to$ SFT $\to$ DPO & 39.8$\pm$0.35 & 1.6$\pm$0.27 & 35.7$\pm$0.12 & 23.2$\pm$0.00 & 3.7$\pm$0.07 & 43.8$\pm$0.91 & 20.1$\pm$0.18 \\
\midrule
\addlinespace[0.3em]
MV & 0.0$\pm$0.00 & 0.0$\pm$0.00 & 0.0$\pm$0.00 & 22.4$\pm$2.59 & 3.0$\pm$0.39 & 26.7$\pm$0.00 & 10.1$\pm$0.28 \\
\quad $\to$ SFT & 41.9$\pm$0.35 & 2.7$\pm$0.00 & 35.6$\pm$0.20 & 17.2$\pm$0.51 & 2.8$\pm$0.49 & 40.9$\pm$0.40 & 17.7$\pm$0.09 \\
\quad $\to$ SFT $\to$ DPO & 41.5$\pm$0.00 & 2.5$\pm$0.16 & 36.2$\pm$0.20 & 19.5$\pm$0.29 & 1.8$\pm$0.17 & 43.3$\pm$0.15 & 18.4$\pm$0.15 \\
\midrule
\addlinespace[0.3em]
MV-16k & 37.8$\pm$0.00 & 3.8$\pm$0.27 & 35.1$\pm$0.31 & 24.9$\pm$0.29 & 8.6$\pm$0.18 & 44.0$\pm$0.40 & 21.6$\pm$0.10 \\
\quad $\to$ SFT & 38.4$\pm$0.00 & 0.5$\pm$0.16 & 34.8$\pm$0.00 & 24.2$\pm$0.00 & 4.1$\pm$0.06 & 43.8$\pm$0.15 & 17.1$\pm$0.02 \\
\quad $\to$ SFT $\to$ DPO & 40.9$\pm$0.00 & 0.4$\pm$0.16 & 35.5$\pm$0.42 & 23.7$\pm$0.00 & 3.7$\pm$0.34 & 45.0$\pm$0.20 & 17.4$\pm$0.05 \\
\bottomrule
\end{tabular}
\end{table}

\begin{table}[htbp]
\centering
\caption{Language suite of the 100B-token mixture composition ablation, before and after Phase~1.}
\label{tab:lang_eval_table1}
\scriptsize
\setlength{\tabcolsep}{2pt}
\begin{tabular}{lrrrrrrrrrrrr}
\toprule
\textbf{Model} & \textbf{ARC-C} & \textbf{ARC-E} & \textbf{BoolQ} & \textbf{CSQA} & \textbf{COPA} & \textbf{HellaS} & \textbf{LAMBADA} & \textbf{MMLU} & \textbf{OBQA} & \textbf{PIQA} & \textbf{WinoG} & \textbf{Avg} \\
\midrule
MV-noinstruct & 32.1 & 60.6 & 58.3 & 18.3 & 66.0 & 45.7 & 45.6 & 25.1 & 32.6 & 68.2 & 54.6 & 46.1 \\
\quad $\to$SFT & 32.1 & 60.7 & 57.2 & 19.3 & 66.0 & 46.5 & 46.6 & 25.1 & 32.8 & 67.9 & 55.1 & 46.3 \\
\quad $\to$SFT $\to$DPO & 32.3 & 60.8 & 57.4 & 19.2 & 66.0 & 46.5 & 46.6 & 25.2 & 32.8 & 67.8 & 55.1 & 46.3 \\
\midrule
\addlinespace[0.3em]
MV-noinstruct-16k & 32.7 & 60.3 & 63.3 & 19.5 & 69.0 & 45.6 & 47.0 & 24.8 & 32.6 & 66.8 & 54.7 & 46.9 \\
\quad $\to$SFT & 31.3 & 59.8 & 60.7 & 18.3 & 67.0 & 46.3 & 46.7 & 24.9 & 32.8 & 66.9 & 55.7 & 46.4 \\
\quad $\to$SFT $\to$DPO & 31.3 & 59.8 & 60.7 & 17.9 & 67.0 & 46.5 & 46.9 & 24.9 & 32.4 & 66.9 & 55.9 & 46.4 \\
\midrule
\addlinespace[0.3em]
MV-noweb & 34.5 & 64.7 & 66.6 & 34.6 & 67.0 & 46.2 & 38.7 & 31.4 & 33.0 & 67.5 & 56.0 & 49.1 \\
\quad $\to$SFT & 32.8 & 63.0 & 64.8 & 35.2 & 69.0 & 46.7 & 40.6 & 33.0 & 31.8 & 67.2 & 55.2 & 49.0 \\
\quad $\to$SFT $\to$DPO & 32.8 & 63.0 & 64.8 & 35.5 & 69.0 & 46.8 & 40.7 & 33.0 & 32.0 & 67.2 & 55.0 & 49.1 \\
\midrule
\addlinespace[0.3em]
MV-noweb-16k & 35.6 & 65.2 & 69.8 & 36.6 & 70.0 & 45.4 & 40.5 & 32.1 & 32.4 & 67.1 & 55.8 & 50.0 \\
\quad $\to$SFT & 32.8 & 63.3 & 66.4 & 34.2 & 69.0 & 46.4 & 41.0 & 33.1 & 32.8 & 67.0 & 56.2 & 49.3 \\
\quad $\to$SFT $\to$DPO & 32.9 & 63.5 & 66.6 & 34.2 & 69.0 & 46.5 & 41.2 & 33.1 & 33.2 & 67.0 & 56.4 & 49.4 \\
\midrule
\addlinespace[0.3em]
MV & 34.4 & 64.6 & 70.9 & 31.4 & 67.0 & 48.5 & 43.8 & 32.5 & 33.8 & 68.4 & 57.7 & 50.3 \\
\quad $\to$SFT & 33.9 & 63.8 & 70.5 & 31.9 & 69.0 & 49.3 & 45.0 & 33.0 & 33.6 & 68.7 & 57.7 & 50.6 \\
\quad $\to$SFT $\to$DPO & 33.9 & 64.0 & 70.7 & 32.0 & 70.0 & 49.4 & 45.0 & 33.1 & 33.4 & 68.7 & 57.5 & 50.7 \\
\midrule
\addlinespace[0.3em]
MV-16k & 34.7 & 65.0 & 67.7 & 29.9 & 67.0 & 47.1 & 44.6 & 32.6 & 32.8 & 67.9 & 57.1 & 49.7 \\
\quad $\to$SFT & 33.4 & 64.2 & 69.2 & 29.2 & 68.0 & 48.8 & 45.0 & 32.4 & 32.6 & 68.3 & 58.7 & 50.0 \\
\quad $\to$SFT $\to$DPO & 33.4 & 64.3 & 69.4 & 29.6 & 68.0 & 49.0 & 45.2 & 32.4 & 32.8 & 68.5 & 58.9 & 50.1 \\
\bottomrule
\end{tabular}
\end{table}

\begin{table}[t]
\centering
\caption{Statistics for the 100B mixture composition ablation of Section~\ref{sec:ablations}, under Protocol~A like Table~\ref{tab:evalchemy_table1}. Differences are the ablation minus the full 100B mixture (MV-100), in points, so negative values mean the ablation is worse. The method is that of Table~\ref{tab:stat-summary}: each item is scored as its mean over the three decoding seeds, and the 95\% intervals come from the paired item-level bootstrap of Appendix~\ref{app:stats}, with items resampled within each benchmark, IFEval's prompts with all their instructions, and 20{,}000 replicates. $q$ is the Benjamini--Hochberg adjusted $q$-value, computed within each column for the per-task rows and over the twelve suite average rows. $n$ is the number of scored items: HumanEval counts its 164 Python problems and IFEval the 769 instructions of its 500 prompts. A dash marks a benchmark on which both models score zero on every item, which is not tested.}
\label{tab:stat-summary-ablation}
\footnotesize
\setlength{\tabcolsep}{3pt}
\begin{tabular}{@{}l r c l r c l@{}}
\toprule
 & \multicolumn{3}{c}{MV-noweb $-$ MV-100} & \multicolumn{3}{c}{MV-noinstruct $-$ MV-100} \\
\cmidrule(l{4pt}r{4pt}){2-4} \cmidrule(l{4pt}r{4pt}){5-7}
Setting or task & $\Delta$ pp & 95\% CI & $q$ & $\Delta$ pp & 95\% CI & $q$ \\
\midrule
\multicolumn{7}{@{}l}{\emph{Eleven-task suite average}} \\
Base, 4K & $+10.0$ & $[+8.6,\,+11.4]$ & $<0.001$ & $-3.7$ & $[-4.7,\,-2.7]$ & $<0.001$ \\
Tulu3 SFT, 4K & $+1.2$ & $[+0.0,\,+2.5]$ & $0.060$ & $-9.0$ & $[-10.3,\,-7.8]$ & $<0.001$ \\
SFT$\to$DPO, 4K & $+1.5$ & $[+0.1,\,+3.0]$ & $0.047$ & $-9.1$ & $[-10.5,\,-7.7]$ & $<0.001$ \\
Base, 16K & $+0.1$ & $[-1.4,\,+1.6]$ & $0.932$ & $-12.9$ & $[-14.3,\,-11.5]$ & $<0.001$ \\
Tulu3 SFT, 16K & $+2.5$ & $[+1.1,\,+3.9]$ & $<0.001$ & $-7.4$ & $[-8.6,\,-6.3]$ & $<0.001$ \\
SFT$\to$DPO, 16K & $+2.7$ & $[+1.2,\,+4.2]$ & $<0.001$ & $-7.7$ & $[-8.8,\,-6.5]$ & $<0.001$ \\
\midrule
\multicolumn{7}{@{}l}{\emph{Per task, after Tulu3 SFT at 16K}} \\
AIME24 ($n{=}30$) & $+3.3$ & $[+0.0,\,+10.0]$ & $0.916$ & --- & --- & --- \\
AIME25 ($n{=}30$) & --- & --- & --- & --- & --- & --- \\
AMC23 ($n{=}40$) & $+7.5$ & $[+0.0,\,+17.5]$ & $0.210$ & --- & --- & --- \\
MATH500 ($n{=}500$) & $+17.5$ & $[+13.8,\,+21.4]$ & $<0.001$ & $-3.5$ & $[-5.5,\,-1.5]$ & $<0.001$ \\
GSM8K ($n{=}1319$) & $-3.2$ & $[-6.0,\,-0.3]$ & $0.155$ & $-32.1$ & $[-34.7,\,-29.4]$ & $<0.001$ \\
HumanEval ($n{=}164$) & $+2.8$ & $[-3.9,\,+9.6]$ & $0.838$ & $-23.4$ & $[-30.5,\,-16.5]$ & $<0.001$ \\
LiveCodeBench ($n{=}369$) & $+1.4$ & $[+0.0,\,+3.0]$ & $0.170$ & $-0.3$ & $[-1.1,\,+0.4]$ & $0.677$ \\
MBPP ($n{=}500$) & $-0.1$ & $[-3.4,\,+3.1]$ & $0.942$ & $-18.9$ & $[-23.1,\,-14.9]$ & $<0.001$ \\
GPQA-Diamond ($n{=}198$) & $-1.2$ & $[-7.1,\,+4.7]$ & $0.916$ & $+1.7$ & $[-6.7,\,+9.9]$ & $0.713$ \\
JEEBench ($n{=}515$) & $-0.5$ & $[-2.5,\,+1.4]$ & $0.916$ & $-2.1$ & $[-3.9,\,-0.3]$ & $0.036$ \\
IFEval ($n{=}769$) & $-0.3$ & $[-3.7,\,+3.2]$ & $0.942$ & $-3.4$ & $[-6.9,\,+0.1]$ & $0.079$ \\
\bottomrule
\end{tabular}
\end{table}

\subsection{Effect of the historical filtering}
\label{sec:decontam_analysis}

This control compares the 300B MixtureVitae checkpoints of the main paper, trained on data after
the historical 13-gram filtering with the default configuration of corpus-assay~\cite{May_corpus-assay_benchmark_contamination_2026}, with checkpoints trained on the same mixture without it, through
the same pipeline (Tables~\ref{tab:evalchemy_table3} and~\ref{tab:lang_eval_table3}). It
compares training with and without that filtering procedure, not with data disjoint from the benchmarks:
the filtered data still hold the items of Appendix~\ref{app:decontam}. The largest change is at
the 4K pretrained base, where the filtering lowers the reasoning suite average by
\pold{decon.change.4k.base.avg.abs} points. The 4K post-trained scores move by at most
\pold{decon.change.4k.post.avg.absmax} points, and the 16K post-trained scores are higher after
the filtering, by \pold{decon.change.16k.sft.avg.abs} points after SFT and
\pold{decon.change.16k.dpo.avg.abs} after DPO. On the language suite, the means of the two
versions differ by less than one point (\plang{decon.orig.all.avg.range} without
the filtering, \plang{decon.clean.all.avg.range} with it). The filtering therefore does not
account for the post-training differences this paper reports. The control covers MixtureVitae
only, since the reference datasets are used as released (Appendix~\ref{app:decontam}).

\begin{table}[ht]
\centering
\caption{Reasoning suite of the 300B MixtureVitae checkpoints trained without and with the historical 13-gram filtering of their data, before and after Phase~1: a check of that procedure, not of benchmark-disjoint data (Appendix~\ref{app:decontam}).}
\label{tab:evalchemy_table3}
\footnotesize
\setlength{\tabcolsep}{3pt}
\begin{tabular}{llrrrrr}
\toprule
\multicolumn{7}{l}{\textbf{(a) Mathematics}} \\
\midrule
 & \textbf{Model} & \textbf{A24} & \textbf{A25} & \textbf{AMC} & \textbf{M500} & \textbf{GSM8K} \\
\midrule
\multirow{6}{*}{\rotatebox{90}{\shortstack{Without\\ filtering}}} & MV & 0.0$\pm$0.00 & 0.0$\pm$0.00 & 13.3$\pm$1.44 & 13.7$\pm$0.23 & 53.6$\pm$0.00 \\
 & \quad $\to$ SFT & 3.3$\pm$0.00 & 0.0$\pm$0.00 & 10.0$\pm$2.50 & 19.7$\pm$0.81 & 50.0$\pm$0.00 \\
 & \quad $\to$ SFT $\to$ DPO & 1.1$\pm$1.92 & 0.0$\pm$0.00 & 10.0$\pm$0.00 & 20.3$\pm$0.42 & 51.1$\pm$0.00 \\
\cmidrule{2-7}
 & MV-16k & 1.1$\pm$1.92 & 0.0$\pm$0.00 & 16.7$\pm$2.89 & 38.6$\pm$0.35 & 62.0$\pm$0.00 \\
 & \quad $\to$ SFT & 0.0$\pm$0.00 & 0.0$\pm$0.00 & 0.0$\pm$0.00 & 25.3$\pm$0.12 & 51.8$\pm$0.00 \\
 & \quad $\to$ SFT $\to$ DPO & 0.0$\pm$0.00 & 0.0$\pm$0.00 & 0.0$\pm$0.00 & 27.3$\pm$0.42 & 52.2$\pm$0.00 \\
\midrule
\addlinespace[0.3em]
\multirow{6}{*}{\rotatebox{90}{With filtering}} & MV & 0.0$\pm$0.00 & 7.8$\pm$5.09 & 5.0$\pm$0.00 & 17.8$\pm$0.72 & 54.1$\pm$0.00 \\
 & \quad $\to$ SFT & 0.0$\pm$0.00 & 0.0$\pm$0.00 & 12.5$\pm$0.00 & 29.5$\pm$0.23 & 49.9$\pm$0.00 \\
 & \quad $\to$ SFT $\to$ DPO & 0.0$\pm$0.00 & 3.3$\pm$0.00 & 10.8$\pm$1.44 & 30.5$\pm$0.12 & 50.2$\pm$0.00 \\
\cmidrule{2-7}
 & MV-16k & 1.1$\pm$1.92 & 3.3$\pm$0.00 & 23.3$\pm$8.04 & 47.0$\pm$0.53 & 60.0$\pm$0.00 \\
 & \quad $\to$ SFT & 3.3$\pm$0.00 & 3.3$\pm$0.00 & 15.0$\pm$0.00 & 35.0$\pm$0.53 & 51.6$\pm$0.00 \\
 & \quad $\to$ SFT $\to$ DPO & 3.3$\pm$0.00 & 1.1$\pm$1.92 & 17.5$\pm$0.00 & 37.0$\pm$0.80 & 52.6$\pm$0.00 \\
\bottomrule
\end{tabular}
\par\medskip
\begin{tabular}{llrrrrrrr}
\toprule
\multicolumn{9}{l}{\textbf{(b) Code, science and instruction following, and the average}} \\
\midrule
 & \textbf{Model} & \textbf{HE} & \textbf{LCB} & \textbf{MBPP} & \textbf{GPQA} & \textbf{JEE} & \textbf{IFE} & \textbf{Avg} \\
\midrule
\multirow{6}{*}{\rotatebox{90}{\shortstack{Without\\ filtering}}} & MV & 46.5$\pm$0.35 & 6.3$\pm$0.41 & 43.5$\pm$0.42 & 25.1$\pm$1.27 & 5.6$\pm$0.29 & 36.4$\pm$0.08 & 22.2$\pm$0.14 \\
 & \quad $\to$ SFT & 51.4$\pm$0.35 & 7.0$\pm$0.31 & 42.7$\pm$0.12 & 26.8$\pm$0.87 & 3.0$\pm$0.40 & 49.3$\pm$0.27 & 23.9$\pm$0.21 \\
 & \quad $\to$ SFT $\to$ DPO & 56.3$\pm$0.70 & 7.5$\pm$0.16 & 43.7$\pm$0.12 & 27.8$\pm$0.00 & 3.3$\pm$0.23 & 51.8$\pm$0.64 & 24.8$\pm$0.22 \\
\cmidrule{2-9}
 & MV-16k & 51.0$\pm$0.35 & 7.7$\pm$0.56 & 42.0$\pm$0.35 & 27.9$\pm$1.27 & 13.4$\pm$0.59 & 47.7$\pm$0.38 & 28.0$\pm$0.29 \\
 & \quad $\to$ SFT & 52.2$\pm$0.35 & 5.7$\pm$0.00 & 43.5$\pm$0.12 & 24.6$\pm$0.29 & 4.1$\pm$0.47 & 56.0$\pm$0.38 & 23.9$\pm$0.08 \\
 & \quad $\to$ SFT $\to$ DPO & 52.8$\pm$0.35 & 6.6$\pm$0.16 & 42.5$\pm$0.42 & 23.4$\pm$0.77 & 3.4$\pm$0.20 & 56.5$\pm$0.78 & 24.1$\pm$0.03 \\
\midrule
\addlinespace[0.3em]
\multirow{6}{*}{\rotatebox{90}{With filtering}} & MV & 13.6$\pm$0.93 & 7.7$\pm$0.16 & 19.5$\pm$0.12 & 24.4$\pm$0.77 & 2.9$\pm$0.51 & 34.7$\pm$0.13 & 17.0$\pm$0.38 \\
 & \quad $\to$ SFT & 44.3$\pm$0.70 & 1.2$\pm$0.16 & 39.9$\pm$0.23 & 20.7$\pm$0.87 & 3.7$\pm$0.55 & 48.0$\pm$0.08 & 22.7$\pm$0.14 \\
 & \quad $\to$ SFT $\to$ DPO & 47.4$\pm$0.35 & 1.0$\pm$0.16 & 41.2$\pm$0.20 & 21.2$\pm$0.00 & 4.5$\pm$0.34 & 49.8$\pm$0.08 & 23.6$\pm$0.17 \\
\cmidrule{2-9}
 & MV-16k & 54.1$\pm$0.35 & 11.5$\pm$0.16 & 40.1$\pm$0.23 & 23.4$\pm$0.29 & 8.0$\pm$0.24 & 47.7$\pm$0.34 & 29.1$\pm$0.69 \\
 & \quad $\to$ SFT & 54.1$\pm$0.35 & 9.7$\pm$0.16 & 40.4$\pm$0.35 & 23.4$\pm$0.29 & 5.1$\pm$0.27 & 51.9$\pm$0.46 & 26.6$\pm$0.11 \\
 & \quad $\to$ SFT $\to$ DPO & 52.6$\pm$0.70 & 9.4$\pm$0.31 & 40.3$\pm$0.12 & 23.4$\pm$0.29 & 6.2$\pm$0.20 & 52.6$\pm$0.60 & 26.9$\pm$0.04 \\
\bottomrule
\end{tabular}
\end{table}

\begin{table}[htbp]
\centering
\caption{Language suite of the 300B MixtureVitae checkpoints trained without and with the historical 13-gram filtering of their data, before and after Phase~1.}
\label{tab:lang_eval_table3}
\scriptsize
\setlength{\tabcolsep}{2pt}
\begin{tabular}{llrrrrrrrrrrrr}
\toprule
\textbf{Base} & \textbf{Model} & \textbf{ARC-C} & \textbf{ARC-E} & \textbf{BoolQ} & \textbf{CSQA} & \textbf{COPA} & \textbf{HellaS} & \textbf{LAMBADA} & \textbf{MMLU} & \textbf{OBQA} & \textbf{PIQA} & \textbf{WinoG} & \textbf{Avg} \\
\midrule
\multirow{6}{*}{\rotatebox{90}{\shortstack{Without\\ filtering}}}
 & MV & 39.6 & 71.3 & 75.0 & 48.7 & 73.0 & 53.9 & 48.2 & 38.0 & 35.2 & 69.6 & 58.3 & 55.5 \\
 & \quad $\to$SFT & 39.0 & 70.4 & 74.6 & 46.8 & 71.0 & 54.9 & 49.8 & 39.8 & 35.0 & 70.1 & 58.3 & 55.4 \\
 & \quad $\to$SFT $\to$DPO & 39.1 & 70.5 & 74.7 & 47.0 & 71.0 & 55.1 & 49.9 & 39.9 & 35.0 & 70.1 & 58.3 & 55.5 \\
\cmidrule{2-14}
 & MV-16k & 39.0 & 71.0 & 74.6 & 50.1 & 72.0 & 54.3 & 48.7 & 37.7 & 35.6 & 70.8 & 57.7 & 55.6 \\
 & \quad $\to$SFT & 38.8 & 70.5 & 74.4 & 48.4 & 72.0 & 54.8 & 49.6 & 38.0 & 34.6 & 70.5 & 58.7 & 55.5 \\
 & \quad $\to$SFT $\to$DPO & 39.1 & 70.7 & 74.5 & 48.2 & 72.0 & 55.0 & 49.9 & 38.1 & 35.0 & 70.5 & 58.7 & 55.6 \\
\midrule
\multirow{6}{*}{\rotatebox{90}{With filtering}}
 & MV & 40.3 & 70.9 & 73.5 & 51.4 & 71.0 & 54.5 & 48.1 & 41.9 & 34.2 & 70.4 & 57.8 & 55.8 \\
 & \quad $\to$SFT & 38.8 & 70.2 & 73.2 & 49.6 & 70.0 & 55.7 & 49.6 & 42.7 & 34.4 & 70.0 & 58.2 & 55.7 \\
 & \quad $\to$SFT $\to$DPO & 38.8 & 70.2 & 73.2 & 50.0 & 71.0 & 55.8 & 49.8 & 42.7 & 34.4 & 70.0 & 58.2 & 55.8 \\
\cmidrule{2-14}
 & MV-16k & 41.6 & 71.4 & 72.6 & 48.8 & 67.0 & 53.1 & 49.4 & 41.1 & 31.8 & 69.7 & 57.9 & 55.0 \\
 & \quad $\to$SFT & 39.2 & 70.2 & 72.9 & 50.4 & 69.0 & 54.9 & 50.0 & 41.9 & 34.2 & 69.9 & 57.5 & 55.5 \\
 & \quad $\to$SFT $\to$DPO & 39.2 & 70.5 & 72.9 & 50.3 & 69.0 & 55.0 & 50.2 & 42.0 & 34.4 & 69.8 & 57.4 & 55.5 \\
\bottomrule
\end{tabular}
\end{table}

\subsection{Smaller scale check at 0.4B}
\label{app:smallscale}
\label{sec:smaller-scale-app}

This check compares a 0.4B MV model with Baguettotron, a 0.32B model trained on the PleIAs
SYNTH mix~\citep{synthpleias2025}, under the same Phase~1 pipeline
(Tables~\ref{tab:evalchemy_table4} and~\ref{tab:lang_eval_table4}). The two differ in size and in
data, so it checks the direction of the effect against another model, not a second scale of the
main comparison. The benchmark overlap of the SYNTH mix is not documented, and MixtureVitae's
pretraining pool holds benchmark items (Appendix~\ref{app:decontam}), so part of either model's
score may reflect overlap with the benchmarks. On
the reasoning suite, Baguettotron stays at \pold{small.bag.avg.min} to \pold{small.bag.avg.max}
across all stages and context lengths, and its HumanEval and MBPP scores are zero in all but one
row each. MV (0.4B) reaches \pold{small.mv04.4k.dpo.avg} after SFT and DPO at 4K, with
\pold{small.mv04.4k.dpo.he} on HumanEval and \pold{small.mv04.4k.dpo.mbpp} on MBPP. On the
language suite MV is ahead as well at 4K, \plang{small.mv04.post.avg.range} after Phase~1 against
\plang{small.bag.all.avg.range}, most on LAMBADA, HellaSwag and CommonsenseQA. Under this
recipe, Phase~1 gives Baguettotron no code performance. Other recipes are not tested.

\begin{table}[ht]
\centering
\caption{Reasoning suite of the 0.4B comparison between MV and Baguettotron, before and after Phase~1.}
\label{tab:evalchemy_table4}
\footnotesize
\setlength{\tabcolsep}{3pt}
\begin{tabular}{lrrrrr}
\toprule
\multicolumn{6}{l}{\textbf{(a) Mathematics}} \\
\midrule
\textbf{Model} & \textbf{A24} & \textbf{A25} & \textbf{AMC} & \textbf{M500} & \textbf{GSM8K} \\
\midrule
Baguettotron & 0.0$\pm$0.00 & 0.0$\pm$0.00 & 0.0$\pm$0.00 & 0.5$\pm$0.31 & 2.4$\pm$0.00 \\
\quad $\to$ SFT & 0.0$\pm$0.00 & 0.0$\pm$0.00 & 0.0$\pm$0.00 & 2.1$\pm$0.23 & 8.0$\pm$0.00 \\
\quad $\to$ SFT $\to$ DPO & 0.0$\pm$0.00 & 0.0$\pm$0.00 & 3.3$\pm$1.44 & 2.8$\pm$0.20 & 7.7$\pm$0.00 \\
\midrule
\addlinespace[0.3em]
Baguettotron 16k & 0.0$\pm$0.00 & 0.0$\pm$0.00 & 0.0$\pm$0.00 & 1.8$\pm$0.20 & 5.4$\pm$0.00 \\
\quad $\to$ SFT & 0.0$\pm$0.00 & 0.0$\pm$0.00 & 5.0$\pm$0.00 & 2.0$\pm$0.20 & 8.3$\pm$0.00 \\
\quad $\to$ SFT $\to$ DPO & 0.0$\pm$0.00 & 0.0$\pm$0.00 & 2.5$\pm$0.00 & 2.9$\pm$0.23 & 8.3$\pm$0.00 \\
\midrule
\addlinespace[0.3em]
MV (0.4B) & 0.0$\pm$0.00 & 0.0$\pm$0.00 & 2.5$\pm$0.00 & 1.0$\pm$0.00 & 29.2$\pm$0.00 \\
\quad $\to$ SFT & 0.0$\pm$0.00 & 0.0$\pm$0.00 & 0.0$\pm$0.00 & 9.1$\pm$0.12 & 23.4$\pm$0.00 \\
\quad $\to$ SFT $\to$ DPO & 0.0$\pm$0.00 & 0.0$\pm$0.00 & 2.5$\pm$0.00 & 11.7$\pm$0.23 & 23.4$\pm$0.00 \\
\midrule
\addlinespace[0.3em]
MV-16k (0.4B) & 0.0$\pm$0.00 & 0.0$\pm$0.00 & 8.3$\pm$1.44 & 19.6$\pm$0.00 & 29.4$\pm$0.00 \\
\quad $\to$ SFT & 0.0$\pm$0.00 & 0.0$\pm$0.00 & 2.5$\pm$0.00 & 9.4$\pm$0.20 & 23.6$\pm$0.00 \\
\quad $\to$ SFT $\to$ DPO & 0.0$\pm$0.00 & 0.0$\pm$0.00 & 5.0$\pm$0.00 & 10.1$\pm$0.42 & 25.0$\pm$0.00 \\
\bottomrule
\end{tabular}
\par\medskip
\begin{tabular}{lrrrrrrr}
\toprule
\multicolumn{8}{l}{\textbf{(b) Code, science and instruction following, and the average}} \\
\midrule
\textbf{Model} & \textbf{HE} & \textbf{LCB} & \textbf{MBPP} & \textbf{GPQA} & \textbf{JEE} & \textbf{IFE} & \textbf{Avg} \\
\midrule
Baguettotron & 0.0$\pm$0.00 & 0.0$\pm$0.00 & 0.0$\pm$0.00 & 21.9$\pm$2.10 & 0.2$\pm$0.00 & 33.7$\pm$0.60 & 5.3$\pm$0.12 \\
\quad $\to$ SFT & 0.0$\pm$0.00 & 0.0$\pm$0.00 & 0.0$\pm$0.00 & 26.3$\pm$0.00 & 1.7$\pm$0.06 & 36.2$\pm$0.27 & 6.8$\pm$0.02 \\
\quad $\to$ SFT $\to$ DPO & 0.0$\pm$0.00 & 0.0$\pm$0.00 & 0.0$\pm$0.00 & 25.3$\pm$0.00 & 1.6$\pm$0.15 & 36.8$\pm$0.30 & 7.0$\pm$0.12 \\
\midrule
\addlinespace[0.3em]
Baguettotron 16k & 1.2$\pm$0.00 & 0.0$\pm$0.00 & 0.0$\pm$0.00 & 21.0$\pm$0.29 & 1.8$\pm$0.22 & 40.4$\pm$0.53 & 6.5$\pm$0.06 \\
\quad $\to$ SFT & 0.0$\pm$0.00 & 0.0$\pm$0.00 & 0.2$\pm$0.00 & 30.3$\pm$0.00 & 1.4$\pm$0.41 & 37.3$\pm$0.33 & 7.7$\pm$0.06 \\
\quad $\to$ SFT $\to$ DPO & 0.0$\pm$0.00 & 0.0$\pm$0.00 & 0.0$\pm$0.00 & 29.8$\pm$0.00 & 1.9$\pm$0.25 & 37.5$\pm$0.40 & 7.5$\pm$0.04 \\
\midrule
\addlinespace[0.3em]
MV (0.4B) & 25.6$\pm$0.00 & 0.5$\pm$0.00 & 8.6$\pm$0.00 & 22.9$\pm$0.58 & 0.8$\pm$0.13 & 25.6$\pm$0.00 & 10.6$\pm$0.04 \\
\quad $\to$ SFT & 28.0$\pm$0.00 & 2.7$\pm$0.00 & 22.4$\pm$0.35 & 27.3$\pm$0.00 & 2.3$\pm$0.08 & 32.5$\pm$0.00 & 13.4$\pm$0.04 \\
\quad $\to$ SFT $\to$ DPO & 29.3$\pm$0.00 & 2.7$\pm$0.00 & 21.6$\pm$0.20 & 27.8$\pm$0.00 & 2.0$\pm$0.19 & 34.3$\pm$0.00 & 14.1$\pm$0.03 \\
\midrule
\addlinespace[0.3em]
MV-16k (0.4B) & 23.2$\pm$0.00 & 1.1$\pm$0.00 & 22.5$\pm$0.23 & 25.8$\pm$0.00 & 4.1$\pm$0.82 & 35.2$\pm$0.00 & 15.4$\pm$0.07 \\
\quad $\to$ SFT & 28.7$\pm$0.00 & 1.2$\pm$0.16 & 20.5$\pm$0.12 & 24.1$\pm$0.29 & 2.8$\pm$0.27 & 37.7$\pm$0.00 & 13.7$\pm$0.06 \\
\quad $\to$ SFT $\to$ DPO & 28.0$\pm$0.00 & 1.4$\pm$0.00 & 20.6$\pm$0.00 & 22.6$\pm$0.29 & 2.1$\pm$0.10 & 38.8$\pm$0.00 & 14.0$\pm$0.02 \\
\bottomrule
\end{tabular}
\end{table}

\begin{table}[htbp]
\centering
\caption{Language suite of the 0.4B comparison between MV and Baguettotron, before and after Phase~1.}
\label{tab:lang_eval_table4}
\scriptsize
\setlength{\tabcolsep}{2pt}
\begin{tabular}{lrrrrrrrrrrrr}
\toprule
\textbf{Model} & \textbf{ARC-C} & \textbf{ARC-E} & \textbf{BoolQ} & \textbf{CSQA} & \textbf{COPA} & \textbf{HellaS} & \textbf{LAMBADA} & \textbf{MMLU} & \textbf{OBQA} & \textbf{PIQA} & \textbf{WinoG} & \textbf{Avg} \\
\midrule
Baguettotron & 32.8 & 58.5 & 60.7 & 19.6 & 56.0 & 36.3 & 29.8 & 26.5 & 30.8 & 60.9 & 53.3 & 42.3 \\
\quad $\to$SFT & 30.5 & 57.5 & 61.1 & 21.5 & 61.0 & 36.3 & 33.0 & 26.2 & 31.6 & 60.9 & 54.6 & 43.1 \\
\quad $\to$SFT $\to$DPO & 30.7 & 57.5 & 61.6 & 21.0 & 61.0 & 36.4 & 33.2 & 26.2 & 31.6 & 60.8 & 54.4 & 43.1 \\
\midrule
\addlinespace[0.3em]
Baguettotron 16k & 31.6 & 57.8 & 57.4 & 20.6 & 60.0 & 35.8 & 33.7 & 26.5 & 31.0 & 61.5 & 55.2 & 42.8 \\
\quad $\to$SFT & 30.5 & 57.2 & 63.6 & 19.7 & 61.0 & 36.3 & 33.0 & 25.8 & 31.4 & 60.9 & 54.4 & 43.1 \\
\quad $\to$SFT $\to$DPO & 30.5 & 57.2 & 63.7 & 19.5 & 61.0 & 36.3 & 33.4 & 25.8 & 31.6 & 61.0 & 54.3 & 43.1 \\
\midrule
\addlinespace[0.3em]
MV (0.4B) & 31.7 & 60.6 & 59.8 & 25.6 & 63.0 & 42.0 & 37.6 & 28.4 & 30.8 & 65.5 & 53.1 & 45.3 \\
\quad $\to$SFT & 29.0 & 58.7 & 50.1 & 24.9 & 63.0 & 42.3 & 39.7 & 28.5 & 30.2 & 65.4 & 53.4 & 44.1 \\
\quad $\to$SFT $\to$DPO & 29.2 & 59.0 & 50.2 & 25.6 & 63.0 & 42.4 & 39.8 & 28.7 & 30.2 & 65.5 & 53.9 & 44.3 \\
\midrule
\addlinespace[0.3em]
MV-16k (0.4B) & 32.0 & 61.1 & 57.9 & 25.8 & 63.0 & 40.6 & 40.6 & 28.4 & 31.8 & 64.7 & 53.6 & 45.4 \\
\quad $\to$SFT & 28.2 & 58.7 & 53.4 & 25.1 & 64.0 & 41.7 & 40.4 & 28.6 & 30.6 & 64.9 & 55.1 & 44.6 \\
\quad $\to$SFT $\to$DPO & 28.3 & 58.8 & 53.5 & 25.1 & 63.0 & 41.7 & 40.7 & 28.6 & 30.6 & 64.6 & 54.9 & 44.5 \\
\bottomrule
\end{tabular}
\end{table}

\FloatBarrier

\subsection{Effect of post-training masking}
\label{sec:masking_analysis}

Prompt token loss masking computes the Phase~1 loss on the response tokens only. It is compared
with the unmasked Phase~1 of the main MV models, the MV rows of Tables~\ref{tab:phase1_zoo_full}
and~\ref{tab:lang_eval_table2}, which Tables~\ref{tab:evalchemy_masking}
and~\ref{tab:lang_eval_masking} do not repeat. Masking raises
the reasoning suite average slightly at every stage (MV \pold{mask.masked.4k.sft.avg} and
\pold{mask.masked.4k.dpo.avg} against \pold{mask.unmasked.4k.sft.avg} and
\pold{mask.unmasked.4k.dpo.avg} at 4K). GSM8K, HumanEval, MBPP and IFEval are higher with
masking at every stage, while AMC23 and MATH500 are lower at three of the four stages. On the
language suite the average barely moves, but HellaSwag is \plang{mask.gap.hellas.range} points
lower with masking in all four rows. Each arm is a single checkpoint per stage, so these small
differences do not separate masking from the variation between training runs.

\begin{table}[htbp]
\centering
\caption{Reasoning suite with prompt token loss masking in Phase~1 post-training (1.7B MixtureVitae, 300B tokens, historically filtered): separate Tulu3 SFT and DPO runs with the loss on the response tokens only, those of Table~\ref{tab:lang_eval_masking}. The unmasked counterparts, separate training runs, are the main MV model's rows of Table~\ref{tab:phase1_zoo_full}. The change in parentheses is the suite average against them: masking raises it by 0.4 to 1.4 points at every stage, and these differences do not affect our comparison.}
\label{tab:evalchemy_masking}
\footnotesize
\setlength{\tabcolsep}{3pt}
\begin{tabular}{lrrrrr}
\toprule
\multicolumn{6}{l}{\textbf{(a) Mathematics}} \\
\midrule
\textbf{Model} & \textbf{A24} & \textbf{A25} & \textbf{AMC} & \textbf{M500} & \textbf{GSM8K} \\
\midrule
MV &  &  &  &  &  \\
\quad $\to$ SFT & 0.0$\pm$0.00 & 0.0$\pm$0.00 & 10.8$\pm$3.82 & 27.0$\pm$0.35 & 52.2$\pm$0.00 \\
\quad $\to$ SFT $\to$ DPO & 0.0$\pm$0.00 & 0.0$\pm$0.00 & 11.7$\pm$1.44 & 28.1$\pm$0.42 & 52.7$\pm$0.00 \\
\midrule
\addlinespace[0.3em]
MV-16k &  &  &  &  &  \\
\quad $\to$ SFT & 0.0$\pm$0.00 & 0.0$\pm$0.00 & 10.0$\pm$0.00 & 35.5$\pm$0.23 & 57.5$\pm$0.00 \\
\quad $\to$ SFT $\to$ DPO & 0.0$\pm$0.00 & 0.0$\pm$0.00 & 15.0$\pm$0.00 & 35.7$\pm$0.46 & 57.8$\pm$0.00 \\
\bottomrule
\end{tabular}
\par\medskip
\begin{tabular}{lrrrrrrr}
\toprule
\multicolumn{8}{l}{\textbf{(b) Code, science and instruction following, and the average}} \\
\midrule
\textbf{Model} & \textbf{HE} & \textbf{LCB} & \textbf{MBPP} & \textbf{GPQA} & \textbf{JEE} & \textbf{IFE} & \textbf{Avg} \\
\midrule
MV &  &  &  &  &  &  &  \\
\quad $\to$ SFT & 53.7$\pm$0.00 & 2.3$\pm$0.41 & 42.6$\pm$0.00 & 19.5$\pm$0.58 & 5.0$\pm$0.46 & 51.7$\pm$0.08 & 24.1$\pm$0.36~{\scriptsize($+1.4$)} \\
\quad $\to$ SFT $\to$ DPO & 53.0$\pm$0.61 & 2.8$\pm$0.41 & 42.1$\pm$0.31 & 20.7$\pm$0.51 & 4.0$\pm$0.33 & 54.6$\pm$0.00 & 24.5$\pm$0.20~{\scriptsize($+0.9$)} \\
\midrule
\addlinespace[0.3em]
MV-16k &  &  &  &  &  &  &  \\
\quad $\to$ SFT & 56.7$\pm$0.00 & 8.1$\pm$0.27 & 41.0$\pm$0.40 & 25.8$\pm$0.00 & 7.2$\pm$0.74 & 55.5$\pm$0.26 & 27.0$\pm$0.09~{\scriptsize($+0.4$)} \\
\quad $\to$ SFT $\to$ DPO & 54.7$\pm$0.70 & 8.1$\pm$0.27 & 41.3$\pm$0.31 & 26.9$\pm$0.29 & 6.8$\pm$0.34 & 56.4$\pm$1.03 & 27.5$\pm$0.15~{\scriptsize($+0.6$)} \\
\bottomrule
\end{tabular}
\end{table}

\begin{table}[htbp]
\centering
\caption{Language understanding with prompt token loss masking in Phase~1 post-training (1.7B MixtureVitae, historically filtered): separate Tulu3 SFT and DPO runs with the loss on the response tokens only. The unmasked counterparts, separate training runs, are the main MV model's rows of Table~\ref{tab:lang_eval_table2}.}
\label{tab:lang_eval_masking}
\scriptsize
\setlength{\tabcolsep}{2pt}
\begin{tabular}{lrrrrrrrrrrrr}
\toprule
\textbf{Model} & \textbf{ARC-C} & \textbf{ARC-E} & \textbf{BoolQ} & \textbf{CSQA} & \textbf{COPA} & \textbf{HellaS} & \textbf{LAMBADA} & \textbf{MMLU} & \textbf{OBQA} & \textbf{PIQA} & \textbf{WinoG} & \textbf{Avg} \\
\midrule
MV &  &  &  &  &  &  &  &  &  &  &  &  \\
\quad $\to$ SFT & 38.7 & 70.1 & 74.6 & 51.8 & 70.0 & 54.9 & 50.1 & 42.5 & 34.6 & 70.2 & 58.5 & 56.0 \\
\quad $\to$ SFT $\to$ DPO & 38.5 & 70.2 & 74.6 & 51.7 & 71.0 & 55.0 & 50.3 & 42.6 & 34.8 & 70.2 & 57.8 & 56.1 \\
\midrule
\addlinespace[0.3em]
MV-16k &  &  &  &  &  &  &  &  &  &  &  &  \\
\quad $\to$ SFT & 39.3 & 70.5 & 74.9 & 50.9 & 68.0 & 53.6 & 50.5 & 42.1 & 34.4 & 70.0 & 57.6 & 55.6 \\
\quad $\to$ SFT $\to$ DPO & 39.4 & 70.5 & 75.1 & 50.6 & 69.0 & 53.7 & 50.7 & 42.1 & 34.2 & 70.1 & 57.6 & 55.7 \\
\bottomrule
\end{tabular}
\end{table}

\FloatBarrier

\section{Limitations and broader impact}
\label{app:limitations}

\paragraph{Experimental coverage.}
Results come from two model scales, 1.7B parameters with a 0.4B cross-check, and two token
budgets, 300B and 100B. These are reference points, not a scaling study, so we do not claim
that the comparisons hold at substantially larger scale. Post-training covers Tulu3 SFT and DPO
and reasoning SFT on 30K samples, without reinforcement learning with verifiable rewards or
larger reasoning budgets. A deficit that these recipes do not recover may be recovered by
others, so we claim only that it is not recovered under the recipes tested. The full
four-dataset comparison is not carried through reasoning SFT: seven of its eight arms undergo
reasoning SFT on OpenThoughts3, all but MixtureVitae without the subset, and only MixtureVitae receives
the three other reasoning corpora.

\paragraph{Attribution and measurement.}
The matched-compute references are the controlled comparisons. The external open-weights
references differ in architecture, tokenizer and pretraining compute, so comparisons with them
attribute outcomes to data and compute jointly. Every comparison is between single trained
checkpoints, and our intervals describe evaluation on fixed checkpoints, so separating mixture
effects from the variation between pretraining runs would require replicate runs.

\paragraph{Truncated reasoning targets.}
In the OpenThoughts3 sample, \povl{tokens.ot3.truncated}\% of the training targets are cut at
16,384 tokens without a supervised end-of-turn token, and \povl{tokens.ot3.unfinished}\% of its
answers as released never close their reasoning, before any cut (Appendix~\ref{app:hyperparams}).
Every OpenThoughts3 run therefore trains on many answers that do not end, which bears on every
Phase~2 result. Under AceReason and Nemotron-Cascade, whose targets end in
\povl{tokens.ar.ended}\% and \povl{tokens.nc.ended}\% of samples, the original reference
mixtures gain at most \povl{t4.ref.ended.max} MATH500 points (Table~\ref{tab:heldout_reasoning}).
Limited MATH500 improvement therefore also occurs with training data with substantially less truncation.
The contribution of truncation to the OpenThoughts3 declines is not isolated.

\paragraph{Benchmark overlap.}
The audit of Appendix~\ref{app:decontam} covers the post-training data and MixtureVitae's
pretraining reasoning sources. The rest of MixtureVitae's pretraining data, the reference
pretraining datasets, which are used as released, and the data of the external models were not
audited, and the benchmark overlap of the SYNTH mix of the 0.4B comparison is not documented.
Whether a 300B-token run drew a given document of the pool is unknown, and the Phase 2 suite
averages retain the \povl{livecodebenchv5.found} LiveCodeBench and \povl{mbpp.found} MBPP
problems found in the audited training data, because only aggregate coding scores are available.
Scores on complete benchmarks can therefore include problems found in training data, and the comparisons without the
identified items are a sensitivity analysis, not an evaluation on uncontaminated items.
Moreover, \povl{corpus.alt.min} to \povl{corpus.alt.max}\% of the alternative corpora's sampled
questions match non-OT3 sources in MixtureVitae's pretraining reasoning pool, so those comparisons
test robustness across data releases without establishing that the fine-tuning questions were
unseen during pretraining. The enriched reference mixtures' copy of the subset also holds
OpenThoughts2 documents that the audit did not cover (Appendix~\ref{app:phase2-enrichment}).

\paragraph{Generalization.}
The study makes no claim about permissive or non-permissive data as classes. The pre-training datasets
tested are instances, not a sample of their populations, and in both classes the outcome
depends on mixture composition, the factor the design isolates. What carries forward is the
statement about reasoning enrichment. Testing it at larger scale, for example by deriving and checking
scaling laws for the front-loading effect, is left to future work.

\paragraph{Broader impact.}\label{app:broader-impact}
In the setting tested, a model pretrained on permissive data can remain competitive after
post-training. Permissive data can be shared together with its recipes and checkpoints, which is
meant to make such experiments easier to inspect, reuse and extend. The models are 1.7B research
checkpoints with the capability and evaluation limits stated above, and the general dual-use
considerations of open model releases apply to them.

\FloatBarrier

\section{Author contributions}
\label{app:contributions}

\begin{itemize}

\item \textbf{Ali Elganzory}: Phase~1 post-training. Trained every Tulu3 SFT and DPO model in
this work and ran their reasoning and instruction-following evaluations, including the
three-seed evaluation under one protocol that the main tables use. Co-designed the experiments
and contributed to the analysis and interpretation of the results. Wrote the table generation
code, prepared the final submission, co-wrote the rebuttal, and released checkpoints and
evaluation records.

\item \textbf{Harsh Raj}: Pretraining and data. Extended every base model to 16K context, trained
the new base models (the retrained reference models, the enriched reference mixtures and
MixtureVitae without OpenThoughts3 at 100B and 300B tokens), and prepared the decontaminated
Dolci data. Ran the general language understanding evaluations. Found the code execution error
that lowered the HumanEval scores, checked the post-training setup, and co-wrote the rebuttal.

\item \textbf{Marianna Nezhurina}: Phase~2 post-training. Set up reasoning post-training on
OpenThoughts3, trained the reasoning SFT runs other than those of the enriched reference
mixtures and of Nemotron-CC-HQ, ran the Phase~2 evaluations with 32K-token generation, and released the Phase~2
responses and scores.

\item \textbf{Victor May}: Proposed and specified the factorial design of reasoning enrichment and
permissiveness, and carried it through reasoning post-training: trained the OpenThoughts3 runs
of the three enriched reference mixtures and every reasoning SFT run of Nemotron-CC-HQ, and
evaluated them and their Tulu3 SFT checkpoints under Protocol~B, and Nemotron-CC-HQ's
OpenThoughts3 models on the language suite. Found that the evaluation samples all MATH500 questions of a run with one seed, and
evaluated MATH500 again with a seed for each question. Decontamination analysis of the post-training data and the benchmark-overlap
audit. Statistical analysis. Paper writing for the submission, the rebuttal and the
camera-ready revision, and figures. Built the reproduction repository: assembled and checked the
evaluation records, generated every table and figure from them, and released the records and
code. Coordinated the camera-ready revision.

\item \textbf{Van Khue Nguyen}: Evaluation support. Analysis of MATH500 answer extraction, and
GSM8K evaluation code and runs.

\item \textbf{David Salinas}: Advice on post-training methods. Diagnosis of the MATH500 drop
after Tulu3 SFT from sampled outputs. A writing pass on the submission, with the pipeline figure
and the token count table.

\item \textbf{Huu Nguyen}: Built the MixtureVitae pretraining corpus and contributed data for
this work. Decontamination of MixtureVitae, input to the study design, the framing of
permissiveness and its legal limits, paper co-writing and supervision.

\item \textbf{Jenia Jitsev}: Project lead and supervision. Research question and scope,
experiment design, compute acquisition, task assignment and deadlines. Provided the open-sci-ref
reference models, diagnosed corrupted training data, and ran early reasoning post-training
experiments. Drafted and revised the paper, made the first submissions, and edited and posted
the rebuttal.

\end{itemize}

\begin{table}[!htbp]
\centering
\caption{Author contributions to this work. Large squares ($\blacksquare$) indicate a major
contribution and plus symbols (+) indicate a supporting contribution.}
\label{tab:contributions}
\footnotesize
\renewcommand{\arraystretch}{1.4}
\begin{tabular}{|l|*{10}{c|}}
\hline
& \rotatebox{90}{Study design\,}
& \rotatebox{90}{Data and pretraining\,}
& \rotatebox{90}{Post-training\,}
& \rotatebox{90}{Evaluation\,}
& \rotatebox{90}{Decontamination\,}
& \rotatebox{90}{Statistical analysis\,}
& \rotatebox{90}{Writing\,}
& \rotatebox{90}{Reproducibility and release\,}
& \rotatebox{90}{Leadership and coordination\,}
& \rotatebox{90}{Advising and supervision\,}
\\ \hline
Ali Elganzory      & +               &                 & $\blacksquare$  & $\blacksquare$  &                 & +               & +               & +               & +               &                 \\ \hline
Harsh Raj          & +               & $\blacksquare$  & +               & $\blacksquare$  & +               &                 & +               & +               &                 &                 \\ \hline
Marianna Nezhurina & +               & +               & $\blacksquare$  & $\blacksquare$  &                 &                 & +               & +               &                 &                 \\ \hline
Victor May         & $\blacksquare$  &                 & +               & $\blacksquare$  & $\blacksquare$  & $\blacksquare$  & $\blacksquare$  & $\blacksquare$  & $\blacksquare$  &                 \\ \hline
Van Khue Nguyen    &                 &                 &                 & +               &                 &                 &                 &                 &                 &                 \\ \hline
David Salinas      &                 &                 &                 & +               &                 &                 & +               &                 &                 & +               \\ \hline
Huu Nguyen         & +               & $\blacksquare$  &                 &                 & +               &                 & +               &                 &                 & $\blacksquare$  \\ \hline
Jenia Jitsev       & $\blacksquare$  & $\blacksquare$  & +               & +               &                 &                 & $\blacksquare$  &                 & $\blacksquare$  & $\blacksquare$  \\ \hline
\end{tabular}
\end{table}
\FloatBarrier

\end{appendix}

\end{document}